%% file: preprint.tex
\def\nvpreprint{}
\documentclass{article}
\input{preamble}

\makeatletter
\def\addcontentsline#1#2#3{%
  \ifnum\pdfstrcmp{#1}{toc}=0
    \begingroup
      \let\label\@gobble
      \ifx\@currentHref\@empty\else
        \expandafter\ifx\csname toclevel@#2\endcsname\relax\else
          \edef\Hy@toclevel{\csname toclevel@#2\endcsname}%
          \Hy@writebookmark{\csname the#2\endcsname}{#3}{\@currentHref}{\Hy@toclevel}{#1}%
        \fi
      \fi
    \endgroup
  \fi}
\makeatother
\hypersetup{bookmarksnumbered=true}

\icmltitlerunning{Prefix-Cache Thrashing: Stability Limits and Admission Control in LLM Agent Serving}

\begin{document}

\twocolumn[
  \icmltitle{Prefix-Cache Thrashing: Stability Limits and\\ Admission Control in LLM Agent Serving}

  \nvauthorblock

  \vskip 0.3in
  \vmark{TITLEEND}%
]

\nvnotice
\hypersetup{pdftitle={Prefix-Cache Thrashing: Stability Limits and Admission Control in LLM Agent Serving}}

\vmark{ABS}\begin{abstract}
\input{sections/abstract}
\end{abstract}

\raggedbottom
\vmark{S1}\input{sections/sec1}
\vmark{S2}\input{sections/sec2}
\vmark{S3}\input{sections/sec5}
\vmark{S4}\input{sections/sec4}
\vmark{S5}\input{sections/sec_cap}
\vmark{S6}\input{sections/sec6}
\raggedbottom
\vmark{S7}\input{sections/sec7}
\label{mainend}\vmark{MAINEND}%

\vmark{STMT}\input{sections/preprint_statements}

\vmark{REFS}%

\input{preprint.bbl}
\clearpage\raggedbottom
\appendix
\counterwithin{theorem}{section}
\let\nvFloatBarrierOn\FloatBarrier
\makeatletter\def\nvColReset{\par\ifx\@toplist\@empty\ifx\@botlist\@empty\if@firstcolumn\ifdim\pagetotal=\z@\global\@colroom\@colht\global\vsize\@colht\fi\fi\fi\fi}\makeatother

\renewcommand{\dbltopfraction}{0.95}\renewcommand{\dblfloatpagefraction}{0.6}\setcounter{dbltopnumber}{3}%
\vmark{APPMETH}\input{sections/lean/app_methodology}

\vmark{APPMOVED}\input{sections/lean/app_empirical}
\FloatBarrier

\renewcommand{\dbltopfraction}{0.9}\renewcommand{\dblfloatpagefraction}{0.5}\setcounter{dbltopnumber}{2}%
\vmark{APPA}\input{sections/lean/appA}
\let\FloatBarrier\relax
\input{sections/lean/unified_appC_ext}

\vmark{APPC}\input{sections/lean/appC}

\input{sections/lean/unified_appD_ext}

\vmark{APPTIME}\input{sections/lean/appTime}
\input{sections/lean/unified_appE_ext}

\input{sections/lean/appRecover}
\vmark{APPB}\input{sections/lean/appB}

\input{sections/lean/unified_appF_ext}
\vmark{APPCAPN}\input{sections/lean/appCapN}

\input{sections/lean/unified_appG_ext}

\vmark{APPFT}\input{sections/lean/appFleetTheory}
\let\FloatBarrier\nvFloatBarrierOn
\FloatBarrier
\vmark{END}%

\end{document}

%% file: preamble.tex
\usepackage[T1]{fontenc}
\ifdefined\pdfgentounicode\input{glyphtounicode}\pdfgentounicode=1\fi
\usepackage{microtype}
\usepackage{graphicx}
\usepackage{booktabs}
\usepackage{array}
\usepackage[shortlabels]{enumitem}
\usepackage{xcolor}
\usepackage{float}
\usepackage{hyperref}
\ifdefined\nvpreprint\usepackage[preprint]{icml2027}\else\usepackage{icml2027}\fi

\usepackage{amsmath}
\usepackage{amssymb}
\usepackage{mathtools}
\usepackage{amsthm}

\renewcommand{\dbltopfraction}{0.9}



\floatstyle{plain}
\newfloat{statementbox}{tbp}{lob}
\floatname{statementbox}{Box}

\makeatletter
\newwrite\nv@marks
\newcount\nv@fc
\gdef\nv@cursec{NONE}
\AtBeginDocument{%
  \immediate\openout\nv@marks=\jobname.marks
  \immediate\write\nv@marks{V4DIMS paperheight=\the\paperheight\space voffset=\the\voffset\space
    hoffset=\the\hoffset\space topmargin=\the\topmargin\space headheight=\the\headheight\space headsep=\the\headsep\space
    textheight=\the\textheight\space textwidth=\the\textwidth\space columnwidth=\the\columnwidth\space
    columnsep=\the\columnsep\space oddsidemargin=\the\oddsidemargin\space baselineskip=\the\baselineskip\space
    textfloatsep=\the\textfloatsep\space dbltextfloatsep=\the\dbltextfloatsep\space intextsep=\the\intextsep}}
\def\vmark#1{\xdef\nv@cursec{#1}\pdfsavepos
  \write\nv@marks{V4MARK #1 p=\thepage\space x=\the\pdflastxpos sp y=\the\pdflastypos sp}}
\g@addto@macro\@floatboxreset{\global\advance\nv@fc\@ne
  \edef\nv@fid{\the\nv@fc}\pdfsavepos
  \edef\nv@tmp{\noexpand\write\nv@marks{V4FLOATPOS \nv@fid\space p=\noexpand\thepage\space
    x=\noexpand\the\noexpand\pdflastxpos sp y=\noexpand\the\noexpand\pdflastypos sp}}\nv@tmp}
\g@addto@macro\@endfloatbox{\immediate\write\nv@marks{V4FLOAT \the\nv@fc\space type=\@captype\space owner=\nv@cursec\space
  ht=\the\ht\@currbox\space dp=\the\dp\@currbox\space wd=\the\wd\@currbox}}
\def\nv@keylog#1#2{\immediate\write\nv@marks{V4KEY undefined \string#1{#2} on input line \the\inputlineno}}
\makeatother

\theoremstyle{plain}
\newtheorem{theorem}{Theorem}
\newtheorem{proposition}[theorem]{Proposition}
\newtheorem{corollary}[theorem]{Corollary}
\newtheorem{lemma}[theorem]{Lemma}
\newtheorem{conjecture}[theorem]{Conjecture}

\theoremstyle{definition}
\newtheorem{example}[theorem]{Example}
\newtheorem{definition}{Definition}

\theoremstyle{remark}
\newtheorem{remark}{Remark}

\input{macros}
\input{labels}
\input{sections/lean/leanmacros}
\usepackage{placeins}

\ifdefined\nvpreprint\input{sections/preprint_front}\fi
\ifdefined\nvkind\ifnum\pdfstrcmp{\nvkind}{app}=0 \AtBeginDocument{\counterwithin{theorem}{section}}\fi\fi

%% file: macros.tex
\newcommand{\lmiss}{\ensuremath{\lambda_{\mathrm{miss}}}}
\newcommand{\lref}{\ensuremath{\lambda_{\mathrm{ref}}}}
\newcommand{\muone}{\ensuremath{\mu_{1}}}
\newcommand{\mub}{\ensuremath{\mu_{b}}}
\newcommand{\mulo}{\ensuremath{\mu_{\mathrm{lo}}}}
\newcommand{\muhi}{\ensuremath{\mu_{\mathrm{hi}}}}
\newcommand{\rhoK}{\ensuremath{\rho}}
\newcommand{\rhoh}{\ensuremath{\rho_{h}}}
\newcommand{\poolM}{\ensuremath{M}}
\newcommand{\Emax}{\ensuremath{E_{\max}}}
\newcommand{\modelK}{the queueing model}
\newcommand{\ModelK}{The queueing model}

\makeatletter
\newcommand{\setstatus}[2]{\expandafter\gdef\csname nv@status@#1\endcsname{#2}}
\newcommand{\setnum}[2]{\expandafter\gdef\csname nv@num@#1\endcsname{#2}}
\newcommand{\setclause}[2]{\expandafter\gdef\csname nv@clause@#1\endcsname{#2}}
\newcommand{\setoutcome}[2]{\expandafter\gdef\csname nv@outcome@#1\endcsname{#2}}
\def\nv@get#1#2#3{%
  \ifcsname nv@#1@#2\endcsname \csname nv@#1@#2\endcsname
  \else \textbf{??#2??}\PackageWarning{v4}{Unknown key \string#3{#2}}\nv@keylog#3{#2}\fi}
\DeclareRobustCommand{\status}[1]{\nv@get{status}{#1}\status}
\DeclareRobustCommand{\num}[1]{\nv@get{num}{#1}\num}
\DeclareRobustCommand{\clause}[1]{\nv@get{clause}{#1}\clause}
\DeclareRobustCommand{\outcome}[1]{\nv@get{outcome}{#1}\outcome}
\def\nv@pw@a{Theorem}\def\nv@pw@b{Proposition}\def\nv@pw@c{Corollary}\def\nv@pw@d{Lemma}\def\nv@pw@e{Remark}
\newif\ifnv@plain
\DeclareRobustCommand{\qstatus}[3]{%
  \nv@plainfalse
  \ifcsname nv@status@#1\endcsname
    \expandafter\let\expandafter\nv@q\csname nv@status@#1\endcsname
    \ifx\nv@q\nv@pw@a\nv@plaintrue\fi \ifx\nv@q\nv@pw@b\nv@plaintrue\fi \ifx\nv@q\nv@pw@c\nv@plaintrue\fi
    \ifx\nv@q\nv@pw@d\nv@plaintrue\fi \ifx\nv@q\nv@pw@e\nv@plaintrue\fi
  \fi
  \ifnv@plain\else#2\status{#1}#3\fi}
\makeatother

\newcommand{\fpath}[1]{\nolinkurl{#1}}

\newcommand{\mustar}{\ensuremath{\mu_{*}}}
\newcommand{\muinf}{\ensuremath{\mu_{\infty}}}
\newcommand{\Wmax}{\ensuremath{W_{\max}}}
\newcommand{\outreq}{\ensuremath{\mathrm{out}}}
\newcommand{\sigmam}{\ensuremath{\sigma^{m}}}
\newcommand{\cemp}{\ensuremath{c_{e}}}
\newcommand{\chit}{\ensuremath{c_{h}}}

%% file: labels.tex
\setstatus{THM1I}{Theorem}
\setstatus{THM1II}{Theorem}
\setstatus{THM1P}{Theorem}
\setstatus{LITTLE}{Theorem}
\setstatus{LOWERFMLEM}{Lemma}
\setstatus{UREML}{Remark}
\setstatus{LOWERFM}{Theorem}
\setstatus{UINFFM}{Proposition}
\setstatus{ULIN}{Corollary}
\setstatus{UCOND}{Proposition}
\setstatus{USHARP}{Corollary}
\setstatus{T31}{Lemma}
\setstatus{G1}{Proposition}
\setstatus{T3SA}{Theorem}
\setstatus{LIFE0}{Lemma}
\setstatus{LIFE2}{Theorem; its product form is proved in these appendices; exponential tool times needed}
\setstatus{HITRULE}{Lemma}
\setstatus{SIM}{simulation of the model}
\setstatus{PPTHM}{Theorem; proof given as changes to printed proofs}
\setstatus{CNLEM}{Lemma; one proof given as changes to a printed proof}
\setstatus{RTLEM}{Lemma}
\setstatus{RTCERT}{Proposition}
\setstatus{RTREF}{Lemma}
\setstatus{RTTRAP}{Proposition; proof given as changes to printed proofs}
\setstatus{RTLOW}{Proposition; proof given as changes to printed proofs}
\setstatus{PFTHM}{Theorem}
\setstatus{PFLEM}{Lemma}
\setstatus{PFCOR}{Theorem}
\setstatus{PFA4}{Theorem, for the open network only}
\setnum{T3SA956}{1.48}
\setnum{T3SA600}{1.16}
\setnum{T3SAN956}{12}
\setnum{T3SAN600}{9}
\setnum{T3SA150}{0.543}
\setnum{T3SA300}{0.750}
\setnum{S5DH}{5.228}
\setnum{PAIRE2SEED}{1/8}
\setnum{CNLF150}{0.5628}
\setnum{CNLF300}{1.2559}
\setnum{CNLF600}{2.2462}
\setnum{CNLF956}{2.9482}
\setnum{CNX150}{0.5696}
\setnum{CNX300}{1.3028}
\setnum{CNX600}{2.4305}
\setnum{CNX956}{3.1870}
\setnum{CNX12}{2.1393}
\setnum{CNNOFIT20}{0.9502}
\setnum{CNWHINV}{3.26184}
\setnum{OPGPUTPBN}{0.03 (0.01--0.05)}
\setnum{OPOTOKBN}{0.85 (0.48--1.03)}
\setnum{OPUTOKBN}{10.2 (4.3--13)}
\setnum{OPFR95BN}{102 (63.2--201)}
\setnum{OPGPUTCN}{0.80 (0.53--1.05)}
\setnum{OPDONEPCN}{1.00 (1.00--1.00)}
\setnum{OPFRP95NOBURST}{0.79--3.35\,s}
\setnum{OPFRP95BURST}{102--435\,s}
\setnum{OPFRP95CAPPED}{191--1{,}169\,s}
\setnum{OPWAITCAPPED}{22--67\%}
\setnum{OPBRANGE}{60--206\,s}
\setnum{OPT-STD135-B}{119}
\setnum{OPT-STD135-GPUT}{368 / 38.2 / 280}
\setnum{OPT-STD135-GPUTP}{368 / 12.0 / 254}
\setnum{OPT-STD135-FR50}{1.39 / 108 / 38.2}
\setnum{OPT-STD135-FR95}{1.76 / 157 / 756}
\setnum{OPT-STD135-OTOK}{148 / 142 / 187}
\setnum{OPT-STD135-WAIT}{53}
\setnum{OPT-STD135R-GPUT}{191}
\setnum{OPT-STD135R-GPUTP}{164}
\setnum{OPT-STD135R-FR50}{27.9}
\setnum{OPT-STD135R-FR95}{984}
\setnum{OPT-STD135R-OTOK}{187}
\setnum{OPT-STD135R-WAIT}{35}
\setnum{OPT-STD165-B}{132}
\setnum{OPT-STD165-GPUT}{445 / 42.8 / 288}
\setnum{OPT-STD165-GPUTP}{445 / 18.0 / 263}
\setnum{OPT-STD165-FR50}{1.46 / 126 / 149}
\setnum{OPT-STD165-FR95}{1.88 / 192 / 817}
\setnum{OPT-STD165-OTOK}{179 / 151 / 217}
\setnum{OPT-STD165-WAIT}{58}
\setnum{OPT-STD165R-GPUT}{225}
\setnum{OPT-STD165R-GPUTP}{200}
\setnum{OPT-STD165R-FR50}{35.4}
\setnum{OPT-STD165R-FR95}{857}
\setnum{OPT-STD165R-OTOK}{217}
\setnum{OPT-STD165R-WAIT}{38}
\setnum{OPT-OWN25-B}{154}
\setnum{OPT-OWN25-GPUT}{664 / 76.5 / 688}
\setnum{OPT-OWN25-GPUTP}{664 / 24.0 / 617}
\setnum{OPT-OWN25-FR50}{1.70 / 153 / 1.92}
\setnum{OPT-OWN25-FR95}{2.30 / 276 / 218}
\setnum{OPT-OWN25-OTOK}{277 / 181 / 318}
\setnum{OPT-OWN25-WAIT}{22}
\setnum{OPT-OWN4-B}{206}
\setnum{OPT-OWN4-GPUT}{1{,}063 / 72.0 / 1{,}028}
\setnum{OPT-OWN4-GPUTP}{1{,}063 / 34.5 / 950}
\setnum{OPT-OWN4-FR50}{2.28 / 229 / 2.61}
\setnum{OPT-OWN4-FR95}{3.24 / 427 / 283}
\setnum{OPT-OWN4-OTOK}{432 / 214 / 470}
\setnum{OPT-OWN4-WAIT}{27}
\setnum{OPT-OWN4R-GPUT}{218}
\setnum{OPT-OWN4R-GPUTP}{182}
\setnum{OPT-OWN4R-FR50}{312}
\setnum{OPT-OWN4R-FR95}{1{,}201}
\setnum{OPT-OWN4R-OTOK}{470}
\setnum{OPT-OWN4R-WAIT}{66}
\setnum{OPT-VLLM135-B}{121}
\setnum{OPT-VLLM135-GPUT}{334 / 32.2 / 265}
\setnum{OPT-VLLM135-GPUTP}{334 / 10.5 / 242}
\setnum{OPT-VLLM135-FR50}{1.41 / 111 / 29.9}
\setnum{OPT-VLLM135-FR95}{1.82 / 172 / 795}
\setnum{OPT-VLLM135-OTOK}{135 / 130 / 174}
\setnum{OPT-VLLM135-WAIT}{52}
\setnum{OPT-VLLM165-B}{131}
\setnum{OPT-VLLM165-GPUT}{407 / 34.5 / 254}
\setnum{OPT-VLLM165-GPUTP}{407 / 12.0 / 225}
\setnum{OPT-VLLM165-FR50}{1.47 / 137 / 165}
\setnum{OPT-VLLM165-FR95}{2.09 / 208 / 818}
\setnum{OPT-VLLM165-OTOK}{165 / 138 / 204}
\setnum{OPT-VLLM165-WAIT}{60}
\setnum{OPT-LLAMA135-B}{147}
\setnum{OPT-LLAMA135-GPUT}{304 / 38.2 / 244}
\setnum{OPT-LLAMA135-GPUTP}{304 / 15.0 / 220}
\setnum{OPT-LLAMA135-FR50}{1.58 / 118 / 48.1}
\setnum{OPT-LLAMA135-FR95}{2.32 / 180 / 866}
\setnum{OPT-LLAMA135-OTOK}{123 / 121 / 163}
\setnum{OPT-LLAMA135-WAIT}{54}
\setnum{OPT-LLAMA165-B}{159}
\setnum{OPT-LLAMA165-GPUT}{374 / 42.8 / 244}
\setnum{OPT-LLAMA165-GPUTP}{374 / 17.2 / 218}
\setnum{OPT-LLAMA165-FR50}{1.67 / 132 / 149}
\setnum{OPT-LLAMA165-FR95}{2.40 / 220 / 859}
\setnum{OPT-LLAMA165-OTOK}{150 / 131 / 189}
\setnum{OPT-LLAMA165-WAIT}{63}
\setnum{OPT-H20015-B}{60}
\setnum{OPT-H20015-GPUT}{1{,}078 / 69.0 / 1{,}004}
\setnum{OPT-H20015-GPUTP}{1{,}078 / 32.2 / 956}
\setnum{OPT-H20015-FR50}{0.66 / 66.4 / 0.69}
\setnum{OPT-H20015-FR95}{0.80 / 105 / 215}
\setnum{OPT-H20015-OTOK}{436 / 375 / 475}
\setnum{OPT-H20015-WAIT}{23}
\setnum{OPT-H2002-B}{65}
\setnum{OPT-H2002-GPUT}{1{,}426 / 57.0 / 1{,}210}
\setnum{OPT-H2002-GPUTP}{1{,}426 / 28.5 / 1{,}178}
\setnum{OPT-H2002-FR50}{0.70 / 96.9 / 0.77}
\setnum{OPT-H2002-FR95}{0.89 / 173 / 241}
\setnum{OPT-H2002-OTOK}{584 / 422 / 623}
\setnum{OPT-H2002-WAIT}{28}
\setnum{OPCRITMODN}{54}
\setnum{OPCRITMODMET}{27}
\setnum{OPCRITMODNM}{24}
\setnum{OPCRITMODPART}{3}
\setnum{RGLV300L060}{0.6}
\setnum{RGU300L060}{0.30}
\setnum{RGF300L060POI}{0.00 [0.00, 0.00] (0.00)}
\setnum{RGF300L060AGT}{0.00 [0.00, 0.00] (0.00)}
\setnum{RGF300L060AZC}{0.01 [0.00, 0.04] (0.05)}
\setnum{RGF300L060AZV}{0.00 [0.00, 0.00] (0.00)}
\setnum{RGF300L060BGT}{0.16 [0.09, 0.23] (0.66)}
\setnum{RGF300L060BGK}{0.03 [0.00, 0.09] (0.30)}
\setnum{RGLV300L100}{1}
\setnum{RGU300L100}{0.50}
\setnum{RGF300L100POI}{0.00 [0.00, 0.00] (0.00)}
\setnum{RGF300L100AGT}{0.12 [0.00, 0.30] (0.14)}
\setnum{RGF300L100AZC}{0.13 [0.04, 0.25] (0.31)}
\setnum{RGF300L100AZV}{0.00 [0.00, 0.00] (0.00)}
\setnum{RGF300L100BGT}{0.55 [0.45, 0.67] (0.96)}
\setnum{RGF300L100BGK}{0.43 [0.23, 0.73] (1.00)}
\setnum{RGLV300L140}{1.4}
\setnum{RGU300L140}{0.70}
\setnum{RGF300L140POI}{0.00 [0.00, 0.00] (0.01)}
\setnum{RGF300L140AGT}{0.46 [0.31, 0.62] (0.61)}
\setnum{RGF300L140AZC}{0.50 [0.36, 0.66] (0.91)}
\setnum{RGF300L140AZV}{0.06 [0.02, 0.10] (0.12)}
\setnum{RGF300L140BGT}{0.72 [0.64, 0.81] (1.00)}
\setnum{RGF300L140BGK}{0.71 [0.51, 0.90] (1.00)}
\setnum{RGLV300L150}{1.5}
\setnum{RGU300L150}{0.75}
\setnum{RGF300L150POI}{0.03 [0.00, 0.06] (0.04)}
\setnum{RGF300L150AGT}{0.57 [0.41, 0.73] (0.78)}
\setnum{RGF300L150AZC}{0.58 [0.43, 0.73] (0.96)}
\setnum{RGF300L150AZV}{0.09 [0.03, 0.17] (0.17)}
\setnum{RGF300L150BGT}{0.75 [0.66, 0.84] (1.00)}
\setnum{RGF300L150BGK}{0.72 [0.53, 0.90] (1.00)}
\setnum{RGLV300L200}{2}
\setnum{RGU300L200}{1.00}
\setnum{RGF300L200POI}{0.43 [0.35, 0.50] (0.75)}
\setnum{RGF300L200AGT}{0.84 [0.75, 0.93] (1.00)}
\setnum{RGF300L200AZC}{0.73 [0.60, 0.84] (1.00)}
\setnum{RGF300L200AZV}{0.65 [0.54, 0.77] (0.96)}
\setnum{RGF300L200BGT}{0.78 [0.70, 0.86] (1.00)}
\setnum{RGF300L200BGK}{0.75 [0.57, 0.95] (1.00)}
\setnum{RGLV300L300}{3}
\setnum{RGU300L300}{1.50}
\setnum{RGF300L300POI}{0.99 [0.98, 0.99] (1.00)}
\setnum{RGF300L300AGT}{0.95 [0.91, 0.99] (1.00)}
\setnum{RGF300L300AZC}{0.86 [0.77, 0.93] (1.00)}
\setnum{RGF300L300AZV}{0.95 [0.91, 0.98] (1.00)}
\setnum{RGF300L300BGT}{0.84 [0.78, 0.91] (1.00)}
\setnum{RGF300L300BGK}{0.91 [0.84, 0.97] (1.00)}
\setnum{RGLV956L100}{1}
\setnum{RGU956L100}{0.15}
\setnum{RGF956L100POI}{0.00 [0.00, 0.00] (0.00)}
\setnum{RGF956L100AGT}{0.00 [0.00, 0.00] (0.00)}
\setnum{RGF956L100AZC}{0.00 [0.00, 0.00] (0.00)}
\setnum{RGF956L100AZV}{0.00 [0.00, 0.00] (0.00)}
\setnum{RGF956L100BGT}{0.11 [0.02, 0.24] (0.24)}
\setnum{RGF956L100BGK}{0.00 [0.00, 0.00] (0.00)}
\setnum{RGLV956L195}{1.95}
\setnum{RGU956L195}{0.30}
\setnum{RGF956L195POI}{0.00 [0.00, 0.00] (0.00)}
\setnum{RGF956L195AGT}{0.00 [0.00, 0.00] (0.00)}
\setnum{RGF956L195AZC}{0.06 [0.00, 0.18] (0.06)}
\setnum{RGF956L195AZV}{0.00 [0.00, 0.00] (0.00)}
\setnum{RGF956L195BGT}{0.52 [0.38, 0.66] (0.82)}
\setnum{RGF956L195BGK}{0.24 [0.06, 0.43] (0.60)}
\setnum{RGLV956L325}{3.25}
\setnum{RGU956L325}{0.50}
\setnum{RGF956L325POI}{0.00 [0.00, 0.00] (0.00)}
\setnum{RGF956L325AGT}{0.14 [0.00, 0.32] (0.14)}
\setnum{RGF956L325AZC}{0.36 [0.21, 0.51] (0.71)}
\setnum{RGF956L325AZV}{0.00 [0.00, 0.00] (0.00)}
\setnum{RGF956L325BGT}{0.73 [0.64, 0.83] (1.00)}
\setnum{RGF956L325BGK}{0.70 [0.51, 0.89] (1.00)}
\setnum{RGLV956L400}{4}
\setnum{RGU956L400}{0.62}
\setnum{RGF956L400POI}{0.00 [0.00, 0.00] (0.00)}
\setnum{RGF956L400AGT}{0.42 [0.24, 0.62] (0.50)}
\setnum{RGF956L400AZC}{0.52 [0.36, 0.68] (0.88)}
\setnum{RGF956L400AZV}{0.04 [0.00, 0.11] (0.04)}
\setnum{RGF956L400BGT}{0.76 [0.67, 0.85] (1.00)}
\setnum{RGF956L400BGK}{0.73 [0.56, 0.91] (1.00)}
\setnum{RGLV956L455}{4.55}
\setnum{RGU956L455}{0.70}
\setnum{RGF956L455POI}{0.00 [0.00, 0.00] (0.00)}
\setnum{RGF956L455AGT}{0.70 [0.52, 0.86] (0.88)}
\setnum{RGF956L455AZC}{0.62 [0.48, 0.75] (1.00)}
\setnum{RGF956L455AZV}{0.12 [0.03, 0.25] (0.20)}
\setnum{RGF956L455BGT}{0.78 [0.71, 0.85] (1.00)}
\setnum{RGF956L455BGK}{0.76 [0.61, 0.92] (1.00)}
\setnum{RGB79}{0.00 to 0.05}
\setnum{RGB911}{0.05 to 0.67}
\setnum{RGB11UP}{0.64 to 1.00}
\setnum{RGPKTH}{0.7}
\setnum{RGHRPCT}{70\%}
\setnum{RGWARM}{3{,}600}
\setnum{RGNPLAN}{25{,}920}
\setnum{RGNDONE}{25{,}470}
\setnum{RGNINF}{450}
\setnum{RGNCAP}{12{,}735}
\setnum{RGCAP300}{20}
\setnum{RGCAP956}{64}
\setnum{RGOFFS}{16}
\setnum{RGSEEDS}{5}
\setnum{RGNCELL}{80}
\setnum{RGNBGK}{20}
\setnum{RGBGKMIN}{50{,}000}
\setnum{RGNLEV}{9}
\setnum{RGSPAN}{3{,}000}
\setnum{RGHITTH}{0.2}
\setnum{RGHOURW}{3{,}610}
\setnum{RGDAGT}{5}
\setnum{RGDAZ}{7}
\setnum{RGDBGT}{121}
\setnum{RGLMISS300}{0.072187}
\setnum{RGLMISS956}{0.072037}
\setnum{RGCON300}{2.0}
\setnum{RGCON956}{6.5}
\setnum{RGMU20}{2.5 to 3.1}
\setnum{RGHR300}{1.40}
\setnum{RGHR956}{4.55}
\setnum{RGAGTPCT}{46\%}
\setnum{RGAGTCI}{31\% to 62\%}
\setnum{RGAGTANY}{61\%}
\setnum{RGAGTEPI}{49}
\setnum{RGPOIPCT}{0.1\%}
\setnum{RGPOIANY}{1 of 80}
\setnum{RGPEAKDAYS}{67 of the 80}
\setnum{RGPEAKP50}{2.36}
\setnum{RGAGT956}{0.70 [0.52, 0.86]}
\setnum{RGHOURLYN}{18 of 18}
\setnum{RGHOURLY}{\ensuremath{-0.02} [\ensuremath{-0.26}, 0.21]}
\setnum{RGCAPWAIT}{1\,s}
\setnum{RGCAPWAIT90}{195\,s}
\setnum{RGCAPWAITMAX}{11{,}948\,s}
\setnum{CAPTGOOD}{3 of 4}
\setnum{CAPTTRAP}{1 of 4}
\setnum{VCUTDRAIN}{4 of 4}
\setnum{RQRESC}{5 of 5}
\setnum{RQTRAP}{5 of 5}
\setnum{RQSIGNP}{0.03125}
\setnum{RQVALID}{10 of 10}
\setnum{RQKNOWN}{3}
\setnum{RQFUHITC}{1.000}
\setnum{RQFUHITU}{0.000}
\setnum{RQDRAIN}{4{,}124 to 5{,}905\,s}
\setnum{RQQEND}{0, 6, 0, 7, 0}
\setnum{TRTBURST}{4 of 4}
\setnum{TRTBURSTCI}{0.39--1}
\setnum{TRTBURSTHIT}{0.000}
\setnum{TRTNOBURST}{3 of 4}
\setnum{TRTNOBURSTCI}{0.19--1}
\setnum{TRTPAIRS}{3 of 4}
\setnum{TRTODDSEED}{304}
\setnum{TRTCAP}{4 of 4}
\setnum{TRTCAPCI}{0.39--1}
\setnum{TRTCUT80}{5 of 5}
\setnum{TRTCUT80CI}{0.47--1}
\setnum{TRTCUT80HITS}{1 of 5}
\setnum{TRTCUT80HITT}{32{,}040\,s}
\setnum{TRTCUT115}{5 of 5}
\setnum{TRTCUT115CI}{0.47--1}
\setnum{TRTBURSTN}{100}
\setnum{TRTR}{2.00}
\setnum{TRTNCAP}{12}
\setnum{TRTLREF}{0.0169387}
\setnum{TRTSESS}{500}
\setnum{TRTSHORT}{76}
\setnum{TRTSHORTPCT}{15.2\%}
\setnum{TRTTURNPCT}{7.3\%}
\setnum{TRTTOKPCT}{17.5\%}
\setnum{TRTWAIT}{94.2\%}
\setnum{TRTWAITMED}{942\,s}
\setnum{BSTSEEDS}{411 to 414}
\setnum{BSTNSEED}{4}
\setnum{BSTRATE}{1.65}
\setnum{BSTRUNS}{44}
\setnum{BSTNARMS}{11}
\setnum{BSTNOBURSTC0}{4 of 4}
\setnum{BSTPREVOTHER}{6}
\setnum{BSTPREVK}{4 of 4}
\setnum{BSTFAILK}{4 of 4}
\setnum{BSTB}{140\,s}
\setnum{BSTCAPN}{20}
\setnum{BSTWIN}{1{,}200 to 6{,}000\,s}
\setnum{BSTGSHED}{0.646}
\setnum{BSTGSHEDCI}{$-0.542$ to $-0.332$}
\setnum{BSTGSHEDLAT}{0.743}
\setnum{BSTGSHEDLATCI}{$-0.419$ to $-0.175$}
\setnum{BSTGHEADROOM}{0.932}
\setnum{BSTGHEADROOMCI}{$-0.131$ to $-0.009$}
\setnum{BSTGAIMD}{1.206}
\setnum{BSTGAIMDCI}{0.027 to 0.362}
\setnum{BSTGAIMDS}{1.176}
\setnum{BSTGAIMDSCI}{0.026 to 0.301}
\setnum{BSTGPARK}{0.778}
\setnum{BSTGPARKCI}{$-0.317$ to $-0.185$}
\setnum{BSTGTTLS}{5.756}
\setnum{BSTGTTLSCI}{1.683 to 1.817}
\setnum{BSTGTTLH}{5.809}
\setnum{BSTGTTLHCI}{1.688 to 1.826}
\setnum{BSTAGAINSTFR}{6}
\setnum{BSTNONEREF}{0.0\%}
\setnum{BSTNONEGOOD}{65.0}
\setnum{BSTNONEGP}{0.0135}
\setnum{BSTNONEWAIT}{0.0\%}
\setnum{BSTNONEWMED}{0\,s}
\setnum{BSTNONEFR95}{184\,s}
\setnum{BSTNOBURSTREF}{0.0\%}
\setnum{BSTNOBURSTGOOD}{575.0}
\setnum{BSTNOBURSTGP}{0.1198}
\setnum{BSTNOBURSTWAIT}{0.0\%}
\setnum{BSTNOBURSTWMED}{0\,s}
\setnum{BSTNOBURSTFR95}{1.88\,s}
\setnum{BSTCAPREF}{0.0\%}
\setnum{BSTCAPGOOD}{379.8}
\setnum{BSTCAPGP}{0.0791}
\setnum{BSTCAPWAIT}{58.4\%}
\setnum{BSTCAPWMED}{117\,s}
\setnum{BSTCAPFR95}{803\,s}
\setnum{BSTSHEDREF}{24.6\%}
\setnum{BSTSHEDGOOD}{584.5}
\setnum{BSTSHEDGP}{0.1218}
\setnum{BSTSHEDWAIT}{0.0\%}
\setnum{BSTSHEDWMED}{0\,s}
\setnum{BSTSHEDFR95}{1.93\,s}
\setnum{BSTSHEDLATREF}{26.2\%}
\setnum{BSTSHEDLATGOOD}{508.5}
\setnum{BSTSHEDLATGP}{0.1059}
\setnum{BSTSHEDLATWAIT}{0.0\%}
\setnum{BSTSHEDLATWMED}{0\,s}
\setnum{BSTSHEDLATFR95}{8.88\,s}
\setnum{BSTHEADROOMREF}{0.0\%}
\setnum{BSTHEADROOMGOOD}{409.8}
\setnum{BSTHEADROOMGP}{0.0854}
\setnum{BSTHEADROOMWAIT}{67.5\%}
\setnum{BSTHEADROOMWMED}{75\,s}
\setnum{BSTHEADROOMFR95}{690\,s}
\setnum{BSTAIMDREF}{0.0\%}
\setnum{BSTAIMDGOOD}{329.5}
\setnum{BSTAIMDGP}{0.0686}
\setnum{BSTAIMDWAIT}{64.2\%}
\setnum{BSTAIMDWMED}{168\,s}
\setnum{BSTAIMDFR95}{803\,s}
\setnum{BSTAIMDSREF}{0.0\%}
\setnum{BSTAIMDSGOOD}{336.0}
\setnum{BSTAIMDSGP}{0.0700}
\setnum{BSTAIMDSWAIT}{63.4\%}
\setnum{BSTAIMDSWMED}{153\,s}
\setnum{BSTAIMDSFR95}{790\,s}
\setnum{BSTPARKREF}{0.0\%}
\setnum{BSTPARKGOOD}{485.2}
\setnum{BSTPARKGP}{0.1011}
\setnum{BSTPARKWAIT}{44.3\%}
\setnum{BSTPARKWMED}{11\,s}
\setnum{BSTPARKFR95}{646\,s}
\setnum{BSTTTLSREF}{0.0\%}
\setnum{BSTTTLSGOOD}{65.8}
\setnum{BSTTTLSGP}{0.0137}
\setnum{BSTTTLSWAIT}{0.0\%}
\setnum{BSTTTLSWMED}{0\,s}
\setnum{BSTTTLSFR95}{181\,s}
\setnum{BSTTTLHREF}{0.0\%}
\setnum{BSTTTLHGOOD}{65.0}
\setnum{BSTTTLHGP}{0.0135}
\setnum{BSTTTLHWAIT}{0.0\%}
\setnum{BSTTTLHWMED}{0\,s}
\setnum{BSTTTLHFR95}{184\,s}
\setnum{BSTSHEDOVERCAP}{1.5}
\setnum{SATNLO}{256}
\setnum{SATNHI}{512}
\setnum{SATSEEDS}{201 to 207}
\setnum{SATRUNS}{7}
\setnum{SATROWS}{31}
\setnum{SATPOOLNAT}{955{,}757}
\setnum{SATXSTAR}{1.019}
\setnum{SATXSTARCI}{[1.009, 1.030]}
\setnum{SATD}{0.007}
\setnum{SATDCI}{[$-0.029$, 0.044]}
\setnum{SATDOFF}{0.001}
\setnum{SATDOFFCI}{[$-0.014$, 0.016]}
\setnum{SATSLIM}{0.03}
\setnum{SATSBAND}{0.06}
\setnum{SATDD}{0.002}
\setnum{SATDDCI}{[$-0.013$, 0.017]}
\setnum{SATWP5}{0.758}
\setnum{SATWP1}{0.140}
\setnum{SATWMEAN}{1.017}
\setnum{SATWWIN}{378}
\setnum{SATWLEN}{100\,s}
\setnum{SATNSTAR}{1.028}
\setnum{SATNSTARCI}{[1.023, 1.033]}
\setnum{SATNRUNS}{4}
\setnum{SATND}{$-0.006$}
\setnum{SATNDCI}{[$-0.061$, 0.049]}
\setnum{SATNDOFF}{$-0.021$}
\setnum{SATNDOFFCI}{[$-0.041$, $-0.001$]}
\setnum{SATNDD}{0.010}
\setnum{SATNDDCI}{[$-0.010$, 0.031]}
\setnum{LREFDEF}{0.071534}
\setnum{LREFSTAR}{0.0729}
\setnum{LREF135}{0.0966}
\setnum{LREF165}{0.1180}
\setnum{LREF080}{0.0572}
\setnum{LREF115}{0.0823}
\setnum{XSTAR165}{62\%}
\setnum{XSTAR135}{32\%}
\setnum{XSTAR115}{13\%}
\setnum{XSTAR080}{21\%}
\setnum{CLCELLK}{3 of 3}
\setnum{HLBRKLO}{0.77}
\setnum{HLBRKHI}{1.08}
\setnum{HLCAPREC}{1 of 7}
\setnum{TMLOWP135}{0.916}
\setnum{TMLOWH135}{14.7}
\setnum{TMLOWH165}{1.7}
\setnum{TMCASCB}{200}
\setnum{TMCASCW}{60\,s}
\setnum{TMSHP135}{\ensuremath{8.76\times10\sp{-5}}}
\setnum{TMSHR135}{\ensuremath{9.38\times10\sp{-6}}}
\setnum{TMSHP165}{\ensuremath{8.60\times10\sp{-4}}}
\setnum{TMSHR165}{\ensuremath{8.09\times10\sp{-5}}}
\setnum{CNHSTAR165}{0.568}
\setnum{CNHSTAR}{0.18 to 0.86}
\setnum{CNGOOD165}{2.06}
\setnum{CNWHWM}{0.3066}
\setnum{CNLM300}{141}
\setnum{CNZBAR12}{11.88}
\setnum{CNZBAR20}{20.01}
\setnum{CNEVERYGOOD300}{7}
\setnum{CNS5D165}{9}
\setnum{CNLAMBDA1}{1.3006}
\setnum{CNBEST956Z12}{0.8867}
\setnum{CNBEST956Z12N}{17}
\setnum{TMLOWP165}{0.293}
\setnum{CNEVERYGOOD600}{14}
\setnum{CNEVERYGOOD956}{23}
\setnum{CNZBAR9}{8.84}
\setnum{CNZBAR64}{64.71}
\setnum{CNN200Z12}{0.9997}
\setnum{CNQZBAR}{17.818}
\setnum{CNQCAP}{46}
\setnum{CNQRATE}{1.635}
\setnum{CNS5D165VAL}{8.627}
\setnum{CSNM150}{3}
\setnum{CSNHAT150}{4}
\setnum{CSNSTAR150}{4}
\setnum{CSRB150}{0.672}
\setnum{CSHITB150}{0.927}
\setnum{CSRA150}{0.609}
\setnum{CSNA150}{4}
\setnum{CSHITA150}{0.828}
\setnum{CSCEIL150}{0.766}
\setnum{CSNM300}{7}
\setnum{CSNHAT300}{8}
\setnum{CSNSTAR300}{7}
\setnum{CSRB300}{1.239}
\setnum{CSHITB300}{0.995}
\setnum{CSRA300}{1.067}
\setnum{CSNA300}{7}
\setnum{CSHITA300}{0.940}
\setnum{CSCEIL300}{1.339}
\setnum{CSNM600}{14}
\setnum{CSNHAT600}{15}
\setnum{CSNSTAR600}{14}
\setnum{CSRB600}{2.151}
\setnum{CSHITB600}{0.986}
\setnum{CSRA600}{1.834}
\setnum{CSNA600}{12}
\setnum{CSHITA600}{0.980}
\setnum{CSCEIL600}{2.678}
\setnum{CSNM956}{23}
\setnum{CSNHAT956}{24}
\setnum{CSNSTAR956}{21}
\setnum{CSRB956}{2.804}
\setnum{CSHITB956}{0.996}
\setnum{CSRA956}{2.419}
\setnum{CSNA956}{18}
\setnum{CSHITA956}{0.984}
\setnum{CSCEIL956}{3.262}
\setnum{CSRA12}{1.959}
\setnum{CSRB12}{1.998}
\setnum{CSCEIL12}{2.296}
\setnum{CSRA9}{1.536}
\setnum{CSRB9}{1.572}
\setnum{CSCEIL9}{1.722}
\setnum{CSC8N150}{4}
\setnum{CSC8N300}{7}
\setnum{CSNFAILREF}{5}
\setnum{CSNNEEDREF}{6}
\setnum{CSNFAIL165}{8}
\setnum{CSFIVEEMAX}{202{,}250}
\setnum{CSNOROOM6}{0.620}
\setnum{CSCEILHAT300}{1.531}
\setnum{CSGAP300}{1.3}
\setnum{CSGAP600}{4.3}
\setnum{CSGAP956}{4.9}
\setnum{GROW165}{23.45}
\setnum{SRWM3}{14.0}
\setnum{CNWHINVN}{3.26}
\setnum{LREFDEF3}{0.0715}
\setnum{CLSLOPELLAMARATE}{1.35}
\setnum{CLCUT85HITS}{0 of 3}
\setnum{FINELENH}{12\,h}
\setnum{FINEP090BELOW}{3 of 3}
\setnum{FINEP090HITS}{3 of 3}
\setnum{FINEP095BELOW}{6 of 6}
\setnum{FINEP095HITS}{1 of 6}
\setnum{FINEP100BELOW}{1 of 6}
\setnum{FINEP100ABOVE}{4 of 6}
\setnum{FINEP100UND}{1 of 6}
\setnum{FINEP100HITS}{0 of 6}
\setnum{FINEP105ABOVE}{6 of 6}
\setnum{FINEP110ABOVE}{3 of 3}
\setnum{FINEN105BELOW}{3 of 6}
\setnum{FINEN105ABOVE}{3 of 6}
\setnum{FINEN105HITS}{2 of 6}
\setnum{FINEL3N}{23}
\setnum{FINEL3BELOW}{10}
\setnum{FINEL3ABOVE}{13}
\setnum{FINEL3WRONG}{2}
\setnum{FINEL3CUT}{0.98515}
\setnum{FINEL4C}{1.0055}
\setnum{FINEL4CI}{[0.9709, 1.0371]}
\setnum{FINEL4OUTLOAD}{1.0121}
\setnum{FINEJPD}{0.014}
\setnum{FINEKN}{20}
\setnum{FINEK1R}{0.502}
\setnum{FINEK1CI}{[0.2835, 0.7206]}
\setnum{FINEKX0}{0.9902}
\setnum{FINEKFIELLER}{[0.9427, 1.0156]}
\setnum{SEEDSPP}{1/1024}
\setnum{SEEDSCP}{1/1024}
\setnum{SEEDSNOBURSTGOOD}{10 of 10}
\setnum{SEEDSBURSTTRAP}{10 of 10}
\setnum{SEEDSRESCUEGOOD}{10 of 10}
\setnum{SEEDSVALID}{30 of 30}
\setnum{SEEDSCALLED}{6 of 10}
\setnum{SEEDSLIST}{500 to 502 and 504 to 510}
\setnum{SEEDSSKIP}{503}
\setnum{SEEDSRATE}{1.65}
\setnum{SEEDSBAND}{1.45 to 1.85}
\setnum{LPMTLSK}{8 of 10}
\setnum{LPMTLSCI}{0.444 to 0.975}
\setnum{LPMTLXFIRST}{8 of 8}
\setnum{LPMTLNK}{10 of 10}
\setnum{LPMTLIK}{0 of 10}
\setnum{LPMTLINEITHER}{10 of 10}
\setnum{LPMTLIREC}{0 of 10}
\setnum{LPMTLIQ}{7 of 10}
\setnum{LPMTLIB}{8}
\setnum{LPMTLIP}{1/256}
\setnum{LPMTTHRESH}{128}
\setnum{CAPRULENSEED}{4}
\setnum{DOSEK25}{0 of 5}
\setnum{DOSEK40}{3 of 5}
\setnum{DOSEK50}{3 of 5}
\setnum{DOSEK60}{4 of 5}
\setnum{DOSEK100}{5 of 5}
\setnum{DOSESIMK25}{3 of 45}
\setnum{DOSESIMK40}{16 of 45}
\setnum{DOSESIMK50}{28 of 45}
\setnum{DOSESIMK60}{37 of 45}
\setnum{DOSESIMK100}{45 of 45}
\setnum{DOSEB1T}{1010}
\setnum{DOSEB1P}{1/6250}
\setnum{DOSEBRLO}{25}
\setnum{DOSEBRHI}{40}
\setnum{DOSESIMB50}{50}
\setnum{DOSEMONO}{5 of 5}
\setnum{DOSENSEED}{5}
\setnum{DOSESEEDS}{600 to 604}
\setnum{DOSENRUN}{25}
\setnum{DOSERATE}{1.65}
\setnum{DOSELEN}{8{,}700\,s}
\setnum{DOSESIMN}{45}
\setnum{DOSELEVLO}{25}
\setnum{DOSELEVHI}{100}
\setnum{DOSELEVELSOR}{25, 40, 50, 60 or 100}
\setnum{GBPOOL300}{300{,}000}
\setnum{GBMODK}{60}
\setnum{GBMODHBAR}{1/15}
\setnum{GBMODE1}{2100}
\setnum{GBMODG}{650}
\setnum{GBMODEMAX}{40{,}450}
\setnum{GBRHO1N9}{\ensuremath{-25{,}700}}
\setnum{GBEPS7}{0.00468}
\setnum{GBEPS8}{0.4376}
\setnum{GBHIT8}{0.562}
\setnum{GBHIT8R}{0.56}
\setnum{GBRB8}{0.8498}
\setnum{BULEVEL}{297{,}900}
\setnum{BUAPSHIFT}{100}
\setnum{BUQ}{14/15}
\setnum{BUK1MAX}{58}
\setnum{BURATE135}{1.35}
\setnum{BURATE165}{1.65}
\setnum{BUW60}{60}
\setnum{BUB200}{200}
\setnum{BUB225}{225}
\setnum{BUB250}{250}
\setnum{BUB300}{300}
\setnum{BUB400}{400}
\setnum{BUB450}{450}
\setnum{BUB500}{500}
\setnum{BUTGT90}{0.9}
\setnum{BUTGT99}{0.99}
\setnum{BUPK1W0R135B200}{0.9154}
\setnum{BUPK1W0R135B225}{0.9980}
\setnum{BUPK1W0R135B250}{0.9999}
\setnum{BUPK1W0R135B300}{0.9999}
\setnum{BUPK1W0R135B400}{0.9999}
\setnum{BUPK1W0R135B450}{0.9999}
\setnum{BUPK1W0R135B500}{0.9999}
\setnum{BUNK1W0R135T90}{199}
\setnum{BUNK1W0R135T99}{215}
\setnum{BUPK1W0R165B200}{0.9789}
\setnum{BUPK1W0R165B225}{0.9999}
\setnum{BUPK1W0R165B250}{0.9999}
\setnum{BUPK1W0R165B300}{0.9999}
\setnum{BUPK1W0R165B400}{0.9999}
\setnum{BUPK1W0R165B450}{0.9999}
\setnum{BUPK1W0R165B500}{0.9999}
\setnum{BUNK1W0R165T90}{193}
\setnum{BUNK1W0R165T99}{204}
\setnum{BUPK1W60R135B200}{0.0398}
\setnum{BUPK1W60R135B225}{0.9606}
\setnum{BUPK1W60R135B250}{0.9990}
\setnum{BUPK1W60R135B300}{0.9999}
\setnum{BUPK1W60R135B400}{0.9999}
\setnum{BUPK1W60R135B450}{0.9999}
\setnum{BUPK1W60R135B500}{0.9999}
\setnum{BUNK1W60R135T90}{219}
\setnum{BUNK1W60R135T99}{235}
\setnum{BUPK1W60R165B200}{0.2732}
\setnum{BUPK1W60R165B225}{0.9931}
\setnum{BUPK1W60R165B250}{0.9999}
\setnum{BUPK1W60R165B300}{0.9999}
\setnum{BUPK1W60R165B400}{0.9999}
\setnum{BUPK1W60R165B450}{0.9999}
\setnum{BUPK1W60R165B500}{0.9999}
\setnum{BUNK1W60R165T90}{212}
\setnum{BUNK1W60R165T99}{224}
\setnum{BUPK142W0R135B400}{0.9777}
\setnum{BUPK142W0R135B450}{0.9999}
\setnum{BUPK142W0R135B500}{0.9999}
\setnum{BUNK142W0R135T90}{387}
\setnum{BUNK142W0R135T99}{407}
\setnum{BUPK142W0R165B400}{0.9965}
\setnum{BUPK142W0R165B450}{0.9999}
\setnum{BUPK142W0R165B500}{0.9999}
\setnum{BUNK142W0R165T90}{378}
\setnum{BUNK142W0R165T99}{393}
\setnum{BUPK142W60R135B400}{0.7317}
\setnum{BUPK142W60R135B450}{0.9990}
\setnum{BUPK142W60R135B500}{0.9999}
\setnum{BUNK142W60R135T90}{410}
\setnum{BUNK142W60R135T99}{431}
\setnum{BUPK142W60R165B400}{0.8919}
\setnum{BUPK142W60R165B450}{0.9999}
\setnum{BUPK142W60R165B500}{0.9999}
\setnum{BUNK142W60R165T90}{401}
\setnum{BUNK142W60R165T99}{417}
\setnum{BUPK1W0R135B200D3}{0.915}
\setnum{BUPK1W0R165B200D3}{0.978}
\setnum{BUPK1W60R135B200D3}{0.039}
\setnum{BUPK1W60R165B200D2}{0.27}
\setnum{BUK1LO}{54}
\setnum{BUK1MID}{55}
\setnum{BUK1HI}{56}
\setnum{BUDIG60}{60}
\setnum{BUDIG90}{90}
\setnum{BUCELLS}{40}
\setnum{BUAGREEEXP}{40}
\setnum{BUNUDGEEXP}{12}
\setnum{BUGRIDTHMAX}{260}
\setnum{BUGRIDVTHMAX}{150}
\setnum{BUGRIDHA}{0.1}
\setnum{BUGRIDHB}{0.25}
\setnum{BUGRIDHC}{0.5}
\setnum{BUCONA}{0.2469263}
\setnum{BUCONB}{66.877276}
\setnum{BUCONAP}{0.2402386}
\setnum{BUCONCMIN}{0.2837757}
\setnum{BUCONCM1}{0.380681}
\setnum{BUCONWM}{13.979362}
\setnum{BUX1WM}{150.2}
\setnum{BUPSI2}{2190}
\setnum{BUEXTH}{8.6}
\setnum{BUEXVTH}{3.8}
\setnum{BUEXH}{0.25}
\setnum{BUEXKAPPA}{181.66}
\setnum{BUEXGAMMA}{3.88}
\setnum{BUEXY}{31{,}103}
\setnum{BUEXLAMBDA0}{420{,}000}
\setnum{BUEXM0}{90{,}997}
\setnum{BUEXCXI}{22.51}
\setnum{BUEXK1}{55}
\setnum{BUEXEPS}{0.0846}
\setnum{BUEXEXPTY}{0.0690}
\setnum{BUEXLEVX1}{141.9}
\setnum{BUEXM0X1}{43}
\setnum{BUEXYX1}{15}
\setnum{BUEXDW}{20}
\setnum{BUEXDK}{190}
\setnum{POOLNSEED}{5}
\setnum{POOLMLO}{250{,}000}
\setnum{POOLMHI}{600{,}000}
\setnum{POOLRATE}{2.5}
\setnum{RESC2NSEED}{10}
\setnum{RESC2TON}{1{,}800\,s}
\setnum{RESC2RATE}{1.65}
\setnum{CRSEEDS}{624 to 627}
\setnum{POOLP7}{\ensuremath{4.26\times10\sp{-14}}}
\setnum{BS135RATE}{1.35}
\setnum{BS135RUNS}{44}
\setnum{BS135NOBURSTC0}{4 of 4}
\setnum{BS135PREVK}{4 of 4}
\setnum{BS135FAILK}{4 of 4}
\setnum{BS135B}{132\,s}
\setnum{BS135GSHED}{0.785}
\setnum{BS135GSHEDCI}{$-0.264$ to $-0.220$}
\setnum{BS135GSHEDLAT}{0.937}
\setnum{BS135GSHEDLATCI}{$-0.102$ to $-0.028$}
\setnum{BS135GHEADROOM}{0.918}
\setnum{BS135GHEADROOMCI}{$-0.105$ to $-0.067$}
\setnum{BS135GAIMD}{1.037}
\setnum{BS135GAIMDCI}{$-0.009$ to 0.082}
\setnum{BS135GAIMDS}{1.079}
\setnum{BS135GAIMDSCI}{$-0.024$ to 0.176}
\setnum{BS135GPARK}{0.871}
\setnum{BS135GPARKCI}{$-0.161$ to $-0.116$}
\setnum{BS135GTTLS}{6.175}
\setnum{BS135GTTLSCI}{1.671 to 1.978}
\setnum{BS135GTTLH}{5.876}
\setnum{BS135GTTLHCI}{1.647 to 1.906}
\setnum{BS135AGAINSTFR}{7}
\setnum{BS135NONEREF}{0.0\%}
\setnum{BS135NONEGP}{0.0138}
\setnum{BS135NONEWAIT}{0.0\%}
\setnum{BS135NONEWMED}{0\,s}
\setnum{BS135NONEFR95}{145\,s}
\setnum{BS135NOBURSTREF}{0.0\%}
\setnum{BS135NOBURSTGP}{0.0971}
\setnum{BS135NOBURSTWAIT}{0.0\%}
\setnum{BS135NOBURSTWMED}{0\,s}
\setnum{BS135NOBURSTFR95}{1.79\,s}
\setnum{BS135CAPREF}{0.0\%}
\setnum{BS135CAPGP}{0.0791}
\setnum{BS135CAPWAIT}{49.8\%}
\setnum{BS135CAPWMED}{7.49\,s}
\setnum{BS135CAPFR95}{773\,s}
\setnum{BS135SHEDREF}{27.5\%}
\setnum{BS135SHEDGP}{0.1007}
\setnum{BS135SHEDWAIT}{0.0\%}
\setnum{BS135SHEDWMED}{0\,s}
\setnum{BS135SHEDFR95}{1.93\,s}
\setnum{BS135SHEDLATREF}{27.9\%}
\setnum{BS135SHEDLATGP}{0.0844}
\setnum{BS135SHEDLATWAIT}{0.0\%}
\setnum{BS135SHEDLATWMED}{0\,s}
\setnum{BS135SHEDLATFR95}{15\,s}
\setnum{BS135HEADROOMREF}{0.0\%}
\setnum{BS135HEADROOMGP}{0.0861}
\setnum{BS135HEADROOMWAIT}{56.6\%}
\setnum{BS135HEADROOMWMED}{2.22\,s}
\setnum{BS135HEADROOMFR95}{660\,s}
\setnum{BS135AIMDREF}{0.0\%}
\setnum{BS135AIMDGP}{0.0763}
\setnum{BS135AIMDWAIT}{53.5\%}
\setnum{BS135AIMDWMED}{23\,s}
\setnum{BS135AIMDFR95}{735\,s}
\setnum{BS135AIMDSREF}{0.0\%}
\setnum{BS135AIMDSGP}{0.0738}
\setnum{BS135AIMDSWAIT}{54.6\%}
\setnum{BS135AIMDSWMED}{63\,s}
\setnum{BS135AIMDSFR95}{782\,s}
\setnum{BS135PARKREF}{0.0\%}
\setnum{BS135PARKGP}{0.0908}
\setnum{BS135PARKWAIT}{36.7\%}
\setnum{BS135PARKWMED}{0\,s}
\setnum{BS135PARKFR95}{601\,s}
\setnum{BS135TTLSREF}{0.0\%}
\setnum{BS135TTLSGP}{0.0129}
\setnum{BS135TTLSWAIT}{0.0\%}
\setnum{BS135TTLSWMED}{0\,s}
\setnum{BS135TTLSFR95}{149\,s}
\setnum{BS135TTLHREF}{0.0\%}
\setnum{BS135TTLHGP}{0.0136}
\setnum{BS135TTLHWAIT}{0.0\%}
\setnum{BS135TTLHWMED}{0\,s}
\setnum{BS135TTLHFR95}{146\,s}
\setnum{BS135SHEDOVERCAP}{1.3}
\setnum{CRVALID}{36 of 36}
\setnum{CRLEN}{8{,}700\,s}
\setnum{CRNPOOL}{955{,}757}
\setnum{CRSPOOL}{300{,}000}
\setnum{CRNRATE}{1.65}
\setnum{CRSRATE}{1.15}
\setnum{CRNCAP8N}{8}
\setnum{CRNCAP12N}{12}
\setnum{CRNCAP21N}{21}
\setnum{CRNCAP32N}{32}
\setnum{CRSCAP5N}{5}
\setnum{CRSCAP7N}{7}
\setnum{CRSCAP20N}{20}
\setnum{CRKWIN}{1{,}800 to 8{,}700\,s}
\setnum{CRHITTH}{0.8}
\setnum{CRNNONEREC}{2 of 4}
\setnum{CRNNONETRAP}{2 of 4}
\setnum{CRNNONEHIT}{2 of 4}
\setnum{CRNNONELOST}{2 of 4}
\setnum{CRNNONEKEEP}{2 of 4}
\setnum{CRNNONEGROW}{2 of 4}
\setnum{CRNCAP8REC}{0 of 4}
\setnum{CRNCAP8TRAP}{0 of 4}
\setnum{CRNCAP8HIT}{4 of 4}
\setnum{CRNCAP8LOST}{0 of 4}
\setnum{CRNCAP8KEEP}{0 of 4}
\setnum{CRNCAP8GROW}{4 of 4}
\setnum{CRNCAP12REC}{0 of 4}
\setnum{CRNCAP12TRAP}{0 of 4}
\setnum{CRNCAP12HIT}{4 of 4}
\setnum{CRNCAP12LOST}{0 of 4}
\setnum{CRNCAP12KEEP}{4 of 4}
\setnum{CRNCAP12GROW}{0 of 4}
\setnum{CRNCAP21REC}{4 of 4}
\setnum{CRNCAP21TRAP}{0 of 4}
\setnum{CRNCAP21HIT}{4 of 4}
\setnum{CRNCAP21LOST}{0 of 4}
\setnum{CRNCAP21KEEP}{4 of 4}
\setnum{CRNCAP21GROW}{0 of 4}
\setnum{CRNCAP32REC}{4 of 4}
\setnum{CRNCAP32TRAP}{0 of 4}
\setnum{CRNCAP32HIT}{4 of 4}
\setnum{CRNCAP32LOST}{0 of 4}
\setnum{CRNCAP32KEEP}{4 of 4}
\setnum{CRNCAP32GROW}{0 of 4}
\setnum{CRSNONEREC}{0 of 4}
\setnum{CRSNONETRAP}{4 of 4}
\setnum{CRSNONEHIT}{0 of 4}
\setnum{CRSNONELOST}{4 of 4}
\setnum{CRSNONEKEEP}{0 of 4}
\setnum{CRSNONEGROW}{4 of 4}
\setnum{CRSCAP5REC}{0 of 4}
\setnum{CRSCAP5TRAP}{0 of 4}
\setnum{CRSCAP5HIT}{4 of 4}
\setnum{CRSCAP5LOST}{0 of 4}
\setnum{CRSCAP5KEEP}{0 of 4}
\setnum{CRSCAP5GROW}{4 of 4}
\setnum{CRSCAP7REC}{0 of 4}
\setnum{CRSCAP7TRAP}{0 of 4}
\setnum{CRSCAP7HIT}{4 of 4}
\setnum{CRSCAP7LOST}{0 of 4}
\setnum{CRSCAP7KEEP}{2 of 4}
\setnum{CRSCAP7GROW}{2 of 4}
\setnum{CRSCAP20REC}{4 of 4}
\setnum{CRSCAP20TRAP}{0 of 4}
\setnum{CRSCAP20HIT}{4 of 4}
\setnum{CRSCAP20LOST}{0 of 4}
\setnum{CRSCAP20KEEP}{4 of 4}
\setnum{CRSCAP20GROW}{0 of 4}
\setnum{PZCAPR}{20}
\setnum{PZCAPRN}{64}
\setnum{RESC2CAPK}{10 of 10}
\setnum{RESC2CAPP}{1/1024}
\setnum{RESC2PARKK}{10 of 10}
\setnum{RESC2PARKP}{1/1024}
\setnum{RESC2HEADROOMK}{3 of 10}
\setnum{RESC2HEADROOMP}{968/1024}
\setnum{RESC2HEADROOMOWNGOOD}{3 of 10}
\setnum{RESC2HEADROOMOWNNEI}{7 of 10}
\setnum{RESC2VALID}{40 of 40}
\setnum{RESC2BURSTTRAP}{10 of 10}
\setnum{RESC2SEEDLIST}{900, 901 and 903 to 910}
\setnum{RESC2LEN}{8{,}700\,s}
\setnum{RESC2TONAFTER}{540\,s}
\setnum{RESC2CAPN}{20}
\setnum{RESC2CAPPAUSED1}{73.4 to 112.4}
\setnum{RESC2PARKPAUSED1}{60.7 to 117.0}
\setnum{RESC2HEADROOMHITK}{10 of 10}
\setnum{RESC2HEADROOMQNEIRNG}{47.9 to 269.7}
\setnum{RESC2CAPRELRNG}{4{,}340 to 6{,}680\,s}
\setnum{EXPNBN}{123}
\setnum{EXPNBLOST}{25}
\setnum{EXPNBRECLOST}{5}
\setnum{EXPNBEDGELOST}{20}
\setnum{EXPNBTOOLN}{12}
\setnum{EXPNBARMN}{40}
\setnum{SEEDSSKIPLOAD}{1.890}
\setnum{BUWTPO135}{0.826}
\setnum{BUWTPO165}{0.937}
\setnum{BUWTPA135}{0.474}
\setnum{BUWTPA165}{0.727}
\setnum{BUWTPOI135}{0.980}
\setnum{BUWTPOI165}{0.997}
\setnum{BUWTPAI135}{0.953}
\setnum{BUWTPAI165}{0.991}
\setnum{BUWTB202}{202}
\setnum{BUWTP202}{0.869}
\setnum{BUWTB205}{205}
\setnum{BUWTP205}{0.914}
\setnum{BUWTB198}{198}
\setnum{BUWTP198}{0.906}
\setnum{BUWTWONE}{8.618}
\setnum{BUWTWONEI}{17.217}
\setnum{BUWTTH135}{8.5}
\setnum{BUWTTH165}{14}
\setnum{BUWTKAP135}{181.247}
\setnum{BUWTKAP165}{205.309}
\setnum{BUWTGAM135}{4.483}
\setnum{BUWTGAM165}{9.443}
\setnum{BUWTMU135}{1.9}
\setnum{BUWTMU165}{1.65}
\setnum{BUWTH}{0.25}
\setnum{BUWTY135}{23{,}308}
\setnum{BUWTY165}{22{,}600}
\setnum{BUWTLAM135}{399{,}607}
\setnum{BUWTLAM165}{400{,}241}
\setnum{BUWTMZ135}{78{,}399}
\setnum{BUWTMZ165}{79{,}741}
\setnum{CELLBRATEONE}{1.25}
\setnum{CELLBBTONE}{2 of 4}
\setnum{CELLBNBONE}{4 of 4}
\setnum{CELLBCRONE}{4 of 4}
\setnum{CELLBTHRONE}{0.007472}
\setnum{CELLBRUNONE0SEED}{0}
\setnum{CELLBRUNONE0HIT}{0}
\setnum{CELLBRUNONE0SLOPE}{0.002206}
\setnum{CELLBRUNONE1SEED}{1}
\setnum{CELLBRUNONE1HIT}{0}
\setnum{CELLBRUNONE1SLOPE}{0.004485}
\setnum{CELLBRUNONE2SEED}{2}
\setnum{CELLBRUNONE2HIT}{0}
\setnum{CELLBRUNONE2SLOPE}{0.01192}
\setnum{CELLBRUNONE3SEED}{3}
\setnum{CELLBRUNONE3HIT}{0}
\setnum{CELLBRUNONE3SLOPE}{0.01420}
\setnum{CELLBRATETWO}{1.50}
\setnum{CELLBBTTWO}{3 of 4}
\setnum{CELLBNBTWO}{4 of 4}
\setnum{CELLBCRTWO}{4 of 4}
\setnum{CELLBTHRTWO}{0.01494}
\setnum{CELLBRUNTWO0SEED}{0}
\setnum{CELLBRUNTWO0HIT}{0}
\setnum{CELLBRUNTWO0SLOPE}{0.01523}
\setnum{CELLBRUNTWO1SEED}{1}
\setnum{CELLBRUNTWO1HIT}{0}
\setnum{CELLBRUNTWO1SLOPE}{0.005132}
\setnum{CELLBRUNTWO2SEED}{2}
\setnum{CELLBRUNTWO2HIT}{0}
\setnum{CELLBRUNTWO2SLOPE}{0.02046}
\setnum{CELLBRUNTWO3SEED}{3}
\setnum{CELLBRUNTWO3HIT}{0}
\setnum{CELLBRUNTWO3SLOPE}{0.01509}
\setnum{CELLBBURSTN}{8}
\setnum{CELLBNRUNS}{24}
\setnum{CELLBNCAP}{18}
\setnum{CELLBSEEDS}{0 to 3}
\setnum{CELLBLEN}{8{,}700\,s}
\setnum{CELLBWIN}{3{,}000\,s}
\setnum{CELLBPOOL}{275{,}000}
\setnum{CELLBTOKTOL}{15\%}
\setnum{CELLBTRAPN}{5}
\setnum{PRQ313RUNS}{313}
\setnum{PRQ313OTHER}{20}
\setnum{SC-RUNLEN}{8{,}700}
\setnum{SC-TBURST}{1{,}200}
\setnum{SC-WLO}{3{,}000}
\setnum{SC-WHI}{7{,}000}
\setnum{SC-AFTLO}{1{,}800}
\setnum{SC-AFTHI}{5{,}800}
\setnum{SC-CENS}{1{,}700}
\setnum{SC-STD-135-TB}{1{,}571}
\setnum{SC-STD-135-TC}{58.6}
\setnum{SC-STD-135-TN}{57.8}
\setnum{SC-STD-135-UB}{25}
\setnum{SC-STD-135-UC}{0}
\setnum{SC-STD-135-UN}{0}
\setnum{SC-STD-135-KB}{9{,}193}
\setnum{SC-STD-135-KC}{654}
\setnum{SC-STD-135-KN}{650}
\setnum{SC-STD-135-GB}{312}
\setnum{SC-STD-135-GC}{381}
\setnum{SC-STD-135-GN}{367}
\setnum{SC-STD-165-TB}{2{,}114}
\setnum{SC-STD-165-TC}{76.5}
\setnum{SC-STD-165-TN}{59.2}
\setnum{SC-STD-165-UB}{35}
\setnum{SC-STD-165-UC}{0}
\setnum{SC-STD-165-UN}{0}
\setnum{SC-STD-165-KB}{8{,}525}
\setnum{SC-STD-165-KC}{661}
\setnum{SC-STD-165-KN}{653}
\setnum{SC-STD-165-GB}{345}
\setnum{SC-STD-165-GC}{486}
\setnum{SC-STD-165-GN}{443}
\setnum{SC-STD-165-RL}{24.2}
\setnum{SC-NAT-25-TB}{4{,}093}
\setnum{SC-NAT-25-TC}{63.4}
\setnum{SC-NAT-25-TN}{63.8}
\setnum{SC-NAT-25-UB}{48}
\setnum{SC-NAT-25-UC}{0}
\setnum{SC-NAT-25-UN}{0}
\setnum{SC-NAT-25-KB}{7{,}375}
\setnum{SC-NAT-25-KC}{650}
\setnum{SC-NAT-25-KN}{650}
\setnum{SC-NAT-25-GB}{407}
\setnum{SC-NAT-25-GC}{671}
\setnum{SC-NAT-25-GN}{671}
\setnum{SC-NAT-25-RL}{35.4}
\setnum{SC-NAT-40-TB}{not reached}
\setnum{SC-NAT-40-TC}{70.4}
\setnum{SC-NAT-40-TN}{70.0}
\setnum{SC-NAT-40-UB}{60}
\setnum{SC-NAT-40-UC}{0}
\setnum{SC-NAT-40-UN}{0}
\setnum{SC-NAT-40-KB}{6{,}158}
\setnum{SC-NAT-40-KC}{650}
\setnum{SC-NAT-40-KN}{650}
\setnum{SC-NAT-40-GB}{491}
\setnum{SC-NAT-40-GC}{1{,}061}
\setnum{SC-NAT-40-GN}{1{,}061}
\setnum{SC-NAT-40-L}{2{,}638}
\setnum{SC-NAT-40-RL}{37.4}
\setnum{SC-VLL-135-TB}{1{,}799}
\setnum{SC-VLL-135-TC}{57.9}
\setnum{SC-VLL-135-TN}{58.1}
\setnum{SC-VLL-135-UB}{28}
\setnum{SC-VLL-135-UC}{0}
\setnum{SC-VLL-135-UN}{0}
\setnum{SC-VLL-135-KB}{9{,}193}
\setnum{SC-VLL-135-KC}{658}
\setnum{SC-VLL-135-KN}{657}
\setnum{SC-VLL-135-GB}{292}
\setnum{SC-VLL-135-GC}{347}
\setnum{SC-VLL-135-GN}{333}
\setnum{SC-VLL-165-TB}{2{,}287}
\setnum{SC-VLL-165-TC}{76.5}
\setnum{SC-VLL-165-TN}{60.6}
\setnum{SC-VLL-165-UB}{37}
\setnum{SC-VLL-165-UC}{0}
\setnum{SC-VLL-165-UN}{0}
\setnum{SC-VLL-165-KB}{8{,}472}
\setnum{SC-VLL-165-KC}{659}
\setnum{SC-VLL-165-KN}{658}
\setnum{SC-VLL-165-GB}{308}
\setnum{SC-VLL-165-GC}{453}
\setnum{SC-VLL-165-GN}{402}
\setnum{SC-HTH-15-TB}{1{,}109}
\setnum{SC-HTH-15-TC}{53.2}
\setnum{SC-HTH-15-TN}{53.1}
\setnum{SC-HTH-15-UB}{18}
\setnum{SC-HTH-15-UC}{0}
\setnum{SC-HTH-15-UN}{0}
\setnum{SC-HTH-15-KB}{9{,}116}
\setnum{SC-HTH-15-KC}{650}
\setnum{SC-HTH-15-KN}{650}
\setnum{SC-HTH-15-GB}{872}
\setnum{SC-HTH-15-GC}{1{,}070}
\setnum{SC-HTH-15-GN}{1{,}070}
\setnum{SC-HTH-20-TB}{1{,}799}
\setnum{SC-HTH-20-TC}{54.0}
\setnum{SC-HTH-20-TN}{53.8}
\setnum{SC-HTH-20-UB}{31}
\setnum{SC-HTH-20-UC}{0}
\setnum{SC-HTH-20-UN}{0}
\setnum{SC-HTH-20-KB}{8{,}173}
\setnum{SC-HTH-20-KC}{669}
\setnum{SC-HTH-20-KN}{667}
\setnum{SC-HTH-20-GB}{992}
\setnum{SC-HTH-20-GC}{1{,}425}
\setnum{SC-HTH-20-GN}{1{,}425}
\setnum{SC-LLA-135-TB}{1{,}882}
\setnum{SC-LLA-135-TC}{63.4}
\setnum{SC-LLA-135-TN}{62.1}
\setnum{SC-LLA-135-UB}{27}
\setnum{SC-LLA-135-UC}{0}
\setnum{SC-LLA-135-UN}{0}
\setnum{SC-LLA-135-KB}{9{,}180}
\setnum{SC-LLA-135-KC}{649}
\setnum{SC-LLA-135-KN}{650}
\setnum{SC-LLA-135-GB}{269}
\setnum{SC-LLA-135-GC}{320}
\setnum{SC-LLA-135-GN}{297}
\setnum{SC-LLA-165-TB}{2{,}170}
\setnum{SC-LLA-165-TC}{81.2}
\setnum{SC-LLA-165-TN}{61.2}
\setnum{SC-LLA-165-UB}{35}
\setnum{SC-LLA-165-UC}{0}
\setnum{SC-LLA-165-UN}{0}
\setnum{SC-LLA-165-KB}{8{,}511}
\setnum{SC-LLA-165-KC}{651}
\setnum{SC-LLA-165-KN}{650}
\setnum{SC-LLA-165-GB}{294}
\setnum{SC-LLA-165-GC}{405}
\setnum{SC-LLA-165-GN}{373}
\setnum{SC-TRC-135-TB}{not reached}
\setnum{SC-TRC-135-TC}{267}
\setnum{SC-TRC-135-TN}{146}
\setnum{SC-TRC-135-UB}{71}
\setnum{SC-TRC-135-UC}{0}
\setnum{SC-TRC-135-UN}{0}
\setnum{SC-TRC-135-KB}{16{,}925}
\setnum{SC-TRC-135-KC}{655}
\setnum{SC-TRC-135-KN}{471}
\setnum{SC-TRC-135-GB}{44}
\setnum{SC-TRC-135-GC}{118}
\setnum{SC-TRC-135-GN}{83}
\setnum{SC-TRC-135-L}{3{,}132}
\setnum{SC-TRC-135-RL}{11.7}
\setnum{SC-TRC-165-TB}{not reached}
\setnum{SC-TRC-165-TC}{333}
\setnum{SC-TRC-165-TN}{159}
\setnum{SC-TRC-165-UB}{72}
\setnum{SC-TRC-165-UC}{0}
\setnum{SC-TRC-165-UN}{0}
\setnum{SC-TRC-165-KB}{15{,}678}
\setnum{SC-TRC-165-KC}{623}
\setnum{SC-TRC-165-KN}{471}
\setnum{SC-TRC-165-GB}{51}
\setnum{SC-TRC-165-GC}{140}
\setnum{SC-TRC-165-GN}{104}
\setnum{SC-TRC-165-L}{3{,}171}
\setnum{SC-TRC-165-RL}{9.5}
\setnum{SC-STD-135-TR}{102}
\setnum{SC-STD-135-UR}{0}
\setnum{SC-STD-135-KR}{758}
\setnum{SC-STD-135-GR}{440}
\setnum{SC-STD-135-RCT}{1.74}
\setnum{SC-STD-165-TR}{118}
\setnum{SC-STD-165-UR}{0}
\setnum{SC-STD-165-KR}{706}
\setnum{SC-STD-165-GR}{523}
\setnum{SC-STD-165-RCT}{1.54}
\setnum{SC-NAT-40-TR}{392}
\setnum{SC-NAT-40-UR}{0}
\setnum{SC-NAT-40-KR}{788}
\setnum{SC-NAT-40-GR}{1{,}277}
\setnum{SC-NAT-40-RCT}{5.57}
\setnum{SC-NNEVERW}{three}
\setnum{SC-NFIN}{9}
\setnum{SC-NROWS}{12}
\setnum{SC-RLLO}{20.8}
\setnum{SC-RLHI}{35.4}
\setnum{SC-RPLO}{20.9}
\setnum{SC-RPHI}{64.6}
\setnum{SC-KRLO}{9.5}
\setnum{SC-KRHI}{25.9}
\setnum{SC-TRC-135-RCN}{1.83}
\setnum{SC-TRC-165-RCN}{2.10}
\setnum{SC-CNNEARN}{seven}
\setnum{SC-CNLO}{0.99}
\setnum{SC-CNHI}{1.02}
\setnum{SC-CN165LO}{1.26}
\setnum{SC-CN165HI}{1.33}
\setnum{SC-NSEED}{3}
\setnum{SC-NSEEDTRC}{4}
\setnum{SC-NRUNS}{123}
\setnum{SC-GATELO}{0}
\setnum{SC-GATEHI}{2}
\setnum{SC-GATE165LO}{10}
\setnum{SC-GATE165HI}{13}
\setnum{SC-TRC-135-GATEC}{41}
\setnum{SC-TRC-135-WAITC}{148}
\setnum{SC-TRC-165-GATEC}{54}
\setnum{SC-TRC-165-WAITC}{286}
\setnum{SNOVANB}{8 of 8}
\setnum{SNOVAB1}{8 of 8}
\setnum{SNOVAB10}{8 of 8}
\setnum{SNOVAB30}{8 of 8}
\setnum{SNOVAP}{1/256}
\setnum{SNOVACPLO}{0.687}
\setnum{SNOVAVALID}{32}
\setnum{SNOVASEEDS}{2601 to 2606, 2608 and 2609}
\setnum{SNOVARATE}{1.65}
\setnum{SNOVABAND}{1.45 to 1.85}
\setnum{SNOVALOADS}{1.553 to 1.824}
\setnum{SNOVADESB1}{48.25}
\setnum{SNOVADESB10}{6.31}
\setnum{SNOVADESB30}{3.20}
\setnum{FLTK1K}{1 of 1}
\setnum{FLTK2K}{3 of 3}
\setnum{FLTK4K}{3 of 3}
\setnum{FLTK5K}{3 of 3}
\setnum{FLTK6K}{3 of 3}
\setnum{FLTK7K}{1 of 1}
\setnum{FLTK8K}{1 of 1}
\setnum{FLTK5M}{4 of 4}
\setnum{FLTS2C}{3 of 3}
\setnum{FLTVALID}{18 of 18}
\setnum{FLTPOOL}{300{,}000}
\setnum{FLTRATE}{1.35}
\setnum{FLTSHARES}{0.50, 0.35 and 0.15}
\setnum{FLTAGENTPREFILLPCT}{96\%}
\setnum{FLTBURSTBIG}{400}
\setnum{FLTBURSTSMALL}{200}
\setnum{FLTBURSTWIN}{the minute from 1{,}200\,s}
\setnum{FLTSEEDS}{820 to 822}
\setnum{FLTNRUNS}{18}
\setnum{FLTLEN}{8{,}700\,s}
\setnum{FLTNOHIT}{0.2}
\setnum{FLTHIT}{0.8}
\setnum{FLTENDWIN}{300\,s}
\setnum{FLTNCAP}{32}
\setnum{FLTGCAP}{128}
\setnum{FLTFCK1}{20 of 20}
\setnum{FLTFCK2}{20 of 20}
\setnum{FLTFCK4}{19 of 20}
\setnum{FLTFCK5}{20 of 20}
\setnum{FLTFCK6}{20 of 20}
\setnum{FLTFCK7}{20 of 20}
\setnum{FLTFCK8}{20 of 20}
\setnum{FLTFCS2}{20 of 20}
\setnum{FLTMULTRNG}{1.30 to 1.41}
\setnum{DCALC1LREF}{0.03712}
\setnum{DCALC1TOK}{5{,}668}
\setnum{DCALC1LREFN}{4 of 4}
\setnum{DCALC1D}{$-0.033$}
\setnum{DCALC1DLO}{$-0.152$}
\setnum{DCALC1DHI}{0.086}
\setnum{DCALC1XSTAR}{0.929}
\setnum{DCALC1XLO}{0.856}
\setnum{DCALC1XHI}{1.003}
\setnum{DCALC1XK}{5 of 6}
\setnum{DCALC2MUMAX}{0.10944}
\setnum{DCALC2NCAP}{24}
\setnum{DCALC2NSTAR}{7}
\setnum{DCALC2XON}{0.922}
\setnum{DCALC3LREF}{0.03766}
\setnum{DCALC3TOK}{5{,}610}
\setnum{DCALC3LREFN}{4 of 4}
\setnum{DCALC3D}{0.027}
\setnum{DCALC3DLO}{$-0.022$}
\setnum{DCALC3DHI}{0.075}
\setnum{DCALC3XSTAR}{0.972}
\setnum{DCALC3XLO}{0.923}
\setnum{DCALC3XHI}{1.020}
\setnum{DCALC3XK}{6 of 6}
\setnum{DCALC4LREF}{0.00779}
\setnum{DCALC4TOK}{4{,}322}
\setnum{DCALC4LREFN}{4 of 4}
\setnum{CR2NSTAR}{7}
\setnum{CR2NSKEEP}{8 of 8}
\setnum{CR2NLCAP}{5}
\setnum{CR2NLKEEP}{2 of 8}
\setnum{CR2NSHITS}{8 of 8}
\setnum{CR2C20KEEP}{8 of 8}
\setnum{CR2NONEREC}{0 of 8}
\setnum{CR2NONETRAP}{2 of 8}
\setnum{CR2NONELOSTK}{8 of 8}
\setnum{CR2NONEGROW}{3 of 8}
\setnum{CR2NONEHIT}{0 of 8}
\setnum{CR2NONEKEEP}{5 of 8}
\setnum{CR2NSREC}{0 of 8}
\setnum{CR2NSTRAP}{0 of 8}
\setnum{CR2NSLOST}{0 of 8}
\setnum{CR2NSGROW}{0 of 8}
\setnum{CR2NLREC}{0 of 8}
\setnum{CR2NLTRAP}{0 of 8}
\setnum{CR2NLLOST}{0 of 8}
\setnum{CR2NLGROW}{6 of 8}
\setnum{CR2NLHITS}{8 of 8}
\setnum{CR2NLRB}{1.5282}
\setnum{CR2NLCEIL}{1.7283}
\setnum{CR2C20REC}{8 of 8}
\setnum{CR2C20TRAP}{0 of 8}
\setnum{CR2C20LOST}{0 of 8}
\setnum{CR2C20GROW}{0 of 8}
\setnum{CR2C20HIT}{8 of 8}
\setnum{CR2CAP20N}{20}
\setnum{CR2VALID}{32 of 32}
\setnum{CR2NSEED}{8}
\setnum{CR2SEEDS}{1721 to 1728}
\setnum{CR2RATE}{1.15}
\setnum{CR2POOL}{300{,}000}
\setnum{T1A40NB}{8 of 8}
\setnum{T1A40B1}{8 of 8}
\setnum{T1A40B10}{8 of 8}
\setnum{T1A40B30}{8 of 8}
\setnum{T1A40HNB}{4 of 4}
\setnum{T1A40HB1}{4 of 4}
\setnum{T1A40NBP}{1/256}
\setnum{T1A40NBCP}{0.687}
\setnum{T1A40B1P}{1/256}
\setnum{T1A40B1CP}{0.687}
\setnum{T1A40B10P}{1/256}
\setnum{T1A40B10CP}{0.687}
\setnum{T1A40B30P}{1/256}
\setnum{T1A40B30CP}{0.687}
\setnum{T1A40HNBP}{1/16}
\setnum{T1A40HNBCP}{0.472}
\setnum{T1A40HB1P}{1/16}
\setnum{T1A40HB1CP}{0.472}
\setnum{T1A40CALLB1}{8 of 8}
\setnum{T1A40CALLB10}{8 of 8}
\setnum{T1A40CALLB30}{7 of 8}
\setnum{T1A40NRUN}{40}
\setnum{T1A40NVALID}{40}
\setnum{T1A40SEEDS}{1510 to 1517}
\setnum{T1A40HSEEDS}{1530 to 1533}
\setnum{T1A40RATE}{1.65}
\setnum{T1A40HRATE}{1.35}
\setnum{T1A40W1}{60\,s}
\setnum{T1A40W10}{600\,s}
\setnum{T1A40W30}{1{,}800\,s}
\setnum{T5APOOL}{300,000}
\setnum{T5AP090BELOW}{2 of 3}
\setnum{T5AP095BELOW}{3 of 6}
\setnum{T5AP095ABOVE}{3 of 6}
\setnum{T5AP105BELOW}{1 of 6}
\setnum{T5AP105ABOVE}{5 of 6}
\setnum{T5AP110ABOVE}{3 of 3}
\setnum{T5AP100BELOW}{2 of 2}
\setnum{T5AL3BELOW}{8}
\setnum{T5AL3ABOVE}{11}
\setnum{T5AL3WRONG}{0}
\setnum{T5AVALID}{20 of 20}
\setnum{T5ASEEDS}{1781 to 1786}
\setnum{T5LENH}{11\,h}
\setnum{T5BPOOL}{200,000}
\setnum{T5BP090BELOW}{2 of 3}
\setnum{T5BP090ABOVE}{1 of 3}
\setnum{T5BP095ABOVE}{5 of 6}
\setnum{T5BP105ABOVE}{6 of 6}
\setnum{T5BP110ABOVE}{3 of 3}
\setnum{T5BP100ABOVE}{2 of 2}
\setnum{T5BL3BELOW}{2}
\setnum{T5BL3ABOVE}{17}
\setnum{T5BVALID}{20 of 20}
\setnum{T5BSEEDS}{1787 to 1792}
\setnum{T5AMAXBELOW}{0.956}
\setnum{T5AMINABOVE}{0.979}
\setnum{T5AFIRTHC}{0.969}
\setnum{T5AFIRTHCI}{[0.938, 0.996]}
\setnum{T5BMAXBELOW}{0.916}
\setnum{T5BMINABOVE}{0.940}
\setnum{T5HITSBACK}{0 of 40}
\setnum{FINELOOLO}{0.9943}
\setnum{FINELOOHI}{1.0147}
\setnum{FINELOOMAXD}{0.012}
\setnum{FINEUNDLO}{1.0017}
\setnum{FINEUNDHI}{1.0106}
\setnum{FINEP300HITS}{4 of 24}
\setnum{RR135K}{7 of 7 valid runs of 8}
\setnum{RR135TRAP}{8 of 8}
\setnum{RR135P}{9/256}
\setnum{RR135CPLO}{0.529}
\setnum{RR200K}{8 of 8}
\setnum{RR200TRAP}{8 of 8}
\setnum{RR200P}{1/256}
\setnum{RR200CPLO}{0.687}
\setnum{RRVALIDRUNS}{31 of 32}
\setnum{RRINVSEED}{1607}
\setnum{RRRATEONE}{1.35}
\setnum{RRRATETWO}{2.0}
\setnum{RRNCAP}{20}
\setnum{RRTON}{1{,}800\,s}
\setnum{RRNSEED}{8}
\setnum{RRNRUNS}{32}
\setnum{FLTC-N-TALL}{15.7}
\setnum{FLTC-N-UALL}{0.0}
\setnum{FLTC-N-TAGT}{69.1}
\setnum{FLTC-N-UAGT}{0.0}
\setnum{FLTC-N-TOK}{752}
\setnum{FLTC-N-GPUH}{1{,}029}
\setnum{FLTC-S2-TALL}{48.6}
\setnum{FLTC-S2-UALL}{2.5}
\setnum{FLTC-S2-TAGT}{97.4}
\setnum{FLTC-S2-UAGT}{7.1}
\setnum{FLTC-S2-TOK}{2{,}279}
\setnum{FLTC-S2-GPUH}{1{,}000}
\setnum{FLTC-E2-TALL}{15.7}
\setnum{FLTC-E2-UALL}{0.0}
\setnum{FLTC-E2-TAGT}{66.4}
\setnum{FLTC-E2-UAGT}{0.0}
\setnum{FLTC-E2-TOK}{751}
\setnum{FLTC-E2-GPUH}{1{,}023}
\setnum{FLTC-S4-TALL}{48.6}
\setnum{FLTC-S4-UALL}{3.4}
\setnum{FLTC-S4-TAGT}{97.5}
\setnum{FLTC-S4-UAGT}{9.4}
\setnum{FLTC-S4-TOK}{2{,}300}
\setnum{FLTC-S4-GPUH}{1{,}010}
\setnum{FLTC-E4-TALL}{283.5}
\setnum{FLTC-E4-UALL}{6.3}
\setnum{FLTC-E4-TAGT}{1196.8}
\setnum{FLTC-E4-UAGT}{17.8}
\setnum{FLTC-E4-TOK}{7{,}755}
\setnum{FLTC-E4-GPUH}{954}
\setnum{FLTC-EC4-TALL}{44.6}
\setnum{FLTC-EC4-UALL}{0.0}
\setnum{FLTC-EC4-TAGT}{91.9}
\setnum{FLTC-EC4-UAGT}{0.0}
\setnum{FLTC-EC4-TOK}{991}
\setnum{FLTC-EC4-GPUH}{1{,}116}
\setnum{FLTC-LO-TALL}{16.1}
\setnum{FLTC-LO-UALL}{0.0}
\setnum{FLTC-LO-TAGT}{70.1}
\setnum{FLTC-LO-UAGT}{0.0}
\setnum{FLTC-LO-TOK}{1{,}556}
\setnum{FLTC-LO-GPUH}{1{,}053}
\setnum{FLTC-G-TALL}{NR}
\setnum{FLTC-G-UALL}{75.8}
\setnum{FLTC-G-TAGT}{NR}
\setnum{FLTC-G-UAGT}{76.9}
\setnum{FLTC-G-TOK}{3{,}354}
\setnum{FLTC-G-GPUH}{523}
\setnum{FLTC-E4EC4-LAT}{6.35}
\setnum{FLTC-S4EC4-LAT}{1.09}
\setnum{FLTC-E4EC4-TOK}{7.8}
\setnum{CELLBPREDONSETMEAS}{27.3}
\setnum{CELLBPREDPEAKMEAS}{2.80}
\setnum{CELLBMSTAR}{1.75}
\setnum{RGRANGE300PCT}{6--72\%}
\setnum{RGRANGE956PCT}{12--78\%}
\setnum{FLTG-NWIN}{4{,}584}
\setnum{FLTG-NNEVER}{3{,}371}
\setnum{FLTG-NEVERPCT}{74}
\setnum{FLTG-COMPPCT}{24}
\setnum{FLTG-ARRMED}{4{,}398}
\setnum{FLTC-EC4-GATEPCT}{22}
\setnum{FLTC-EC4-GATEMED}{677}
\setnum{FLTC-E4EC4-LATLO}{5.07}
\setnum{FLTC-E4EC4-LATHI}{8.22}
\setnum{FLTD-NARR}{13{,}642}
\setnum{FLTD-E4-300}{52.4\%}
\setnum{FLTD-E4-600}{69.7\%}
\setnum{FLTD-E4-1200}{81.7\%}
\setnum{FLTD-E4-P95}{$\ge 2{,}802$}
\setnum{FLTD-EC4-300}{78.1\%}
\setnum{FLTD-EC4-600}{87.1\%}
\setnum{FLTD-EC4-1200}{95.8\%}
\setnum{FLTD-EC4-P95}{1{,}133}
\setnum{FLTD-S4-300}{84.1\%}
\setnum{FLTD-S4-600}{89.1\%}
\setnum{FLTD-S4-1200}{92.9\%}
\setnum{FLTD-S4-P95}{1{,}923--2{,}201}
\setnum{T8SEEDS}{1901--1904}
\setnum{T8NRUNS}{12}
\setnum{T8NCAP}{18}
\setnum{T8TON}{1{,}800\,s}
\setnum{T8RATE}{1.50}
\setnum{T8NOBK}{4 of 4}
\setnum{T8RESCK}{4 of 4}
\setnum{T8ONK}{4 of 4}
\setnum{T8BUTRAPK}{2 of 4}
\setnum{T8BUHITLOST}{4 of 4}
\setnum{T8RELRNG}{4{,}810--5{,}320\,s}
\setnum{T8HITENDRNG}{93.6--94.1\%}
\setnum{T8OUTENDRNG}{2.3--3.5}
\setnum{T8BUOUTENDRNG}{241--289}
\setnum{T8-NB-LAT}{69.3}
\setnum{T8-NB-TOK}{648}
\setnum{T8-NB-GPUH}{78.5}
\setnum{T8-BU-LATCENS}{1{,}938}
\setnum{T8-BU-UNF}{35.9\%}
\setnum{T8-BU-UNFRNG}{28.9--39.3\%}
\setnum{T8-BU-TOK}{9{,}029}
\setnum{T8-BU-GPUH}{63.2}
\setnum{T8-RS-LAT}{174.3}
\setnum{T8-RS-TOK}{752}
\setnum{T8-RS-GPUH}{101.0}
\setnum{T8-BURS-LATCENS}{11.1}
\setnum{T8-BURS-TOK}{12.0}
\setnum{TTD-A40-NB-N}{8}
\setnum{TTD-A40-NB-E2E}{3.96}
\setnum{TTD-A40-NB-TTFT}{0.20}
\setnum{TTD-A40-NB-Q}{0.00}
\setnum{TTD-A40-NB-PF}{0.17}
\setnum{TTD-A40-NB-PCT}{5.0}
\setnum{TTD-A40-NB-DEC}{3.76}
\setnum{TTD-A40-NB-TPOT}{38.0}
\setnum{TTD-A40-NB-EV}{720}
\setnum{TTD-A40-B1-N}{8}
\setnum{TTD-A40-B1-E2E}{259.46}
\setnum{TTD-A40-B1-TTFT}{229.38}
\setnum{TTD-A40-B1-Q}{226.45}
\setnum{TTD-A40-B1-PF}{5.49}
\setnum{TTD-A40-B1-PCT}{87.3}
\setnum{TTD-A40-B1-DEC}{31.55}
\setnum{TTD-A40-B1-TPOT}{324.7}
\setnum{TTD-A40-B1-EV}{5{,}986}
\setnum{TTD-A40-B10-N}{8}
\setnum{TTD-A40-B10-E2E}{250.40}
\setnum{TTD-A40-B10-TTFT}{208.90}
\setnum{TTD-A40-B10-Q}{206.04}
\setnum{TTD-A40-B10-PF}{5.11}
\setnum{TTD-A40-B10-PCT}{83.4}
\setnum{TTD-A40-B10-DEC}{40.99}
\setnum{TTD-A40-B10-TPOT}{422.1}
\setnum{TTD-A40-B10-EV}{5{,}959}
\setnum{TTD-A40-B30-N}{8}
\setnum{TTD-A40-B30-E2E}{204.03}
\setnum{TTD-A40-B30-TTFT}{166.69}
\setnum{TTD-A40-B30-Q}{163.54}
\setnum{TTD-A40-B30-PF}{5.20}
\setnum{TTD-A40-B30-PCT}{81.4}
\setnum{TTD-A40-B30-DEC}{38.44}
\setnum{TTD-A40-B30-TPOT}{401.0}
\setnum{TTD-A40-B30-EV}{5{,}930}
\setnum{TTD-RRL-BU-N}{8}
\setnum{TTD-RRL-BU-E2E}{226.90}
\setnum{TTD-RRL-BU-TTFT}{189.42}
\setnum{TTD-RRL-BU-Q}{185.88}
\setnum{TTD-RRL-BU-PF}{5.47}
\setnum{TTD-RRL-BU-PCT}{82.6}
\setnum{TTD-RRL-BU-DEC}{40.36}
\setnum{TTD-RRL-BU-TPOT}{411.9}
\setnum{TTD-RRL-BU-EV}{5{,}914}
\setnum{TTD-RRL-CP-N}{8}
\setnum{TTD-RRL-CP-E2E}{5.53}
\setnum{TTD-RRL-CP-TTFT}{0.39}
\setnum{TTD-RRL-CP-Q}{0.04}
\setnum{TTD-RRL-CP-PF}{0.32}
\setnum{TTD-RRL-CP-PCT}{7.1}
\setnum{TTD-RRL-CP-DEC}{5.15}
\setnum{TTD-RRL-CP-TPOT}{52.0}
\setnum{TTD-RRL-CP-EV}{1{,}097}
\setnum{TTD-RRH-BU-N}{8}
\setnum{TTD-RRH-BU-E2E}{290.93}
\setnum{TTD-RRH-BU-TTFT}{253.68}
\setnum{TTD-RRH-BU-Q}{250.95}
\setnum{TTD-RRH-BU-PF}{5.08}
\setnum{TTD-RRH-BU-PCT}{87.3}
\setnum{TTD-RRH-BU-DEC}{37.12}
\setnum{TTD-RRH-BU-TPOT}{380.4}
\setnum{TTD-RRH-BU-EV}{6{,}059}
\setnum{TTD-RRH-CP-N}{8}
\setnum{TTD-RRH-CP-E2E}{5.61}
\setnum{TTD-RRH-CP-TTFT}{0.31}
\setnum{TTD-RRH-CP-Q}{0.02}
\setnum{TTD-RRH-CP-PF}{0.26}
\setnum{TTD-RRH-CP-PCT}{5.5}
\setnum{TTD-RRH-CP-DEC}{5.30}
\setnum{TTD-RRH-CP-TPOT}{53.5}
\setnum{TTD-RRH-CP-EV}{1{,}480}
\setnum{TTD-TP4-NB-N}{4}
\setnum{TTD-TP4-NB-E2E}{2.19}
\setnum{TTD-TP4-NB-TTFT}{0.12}
\setnum{TTD-TP4-NB-Q}{0.00}
\setnum{TTD-TP4-NB-PF}{0.10}
\setnum{TTD-TP4-NB-PCT}{5.3}
\setnum{TTD-TP4-NB-DEC}{2.07}
\setnum{TTD-TP4-NB-TPOT}{20.9}
\setnum{TTD-TP4-NB-EV}{996}
\setnum{TTD-TP4-BU-N}{4}
\setnum{TTD-TP4-BU-E2E}{179.14}
\setnum{TTD-TP4-BU-TTFT}{158.04}
\setnum{TTD-TP4-BU-Q}{155.87}
\setnum{TTD-TP4-BU-PF}{3.45}
\setnum{TTD-TP4-BU-PCT}{88.2}
\setnum{TTD-TP4-BU-DEC}{20.58}
\setnum{TTD-TP4-BU-TPOT}{211.4}
\setnum{TTD-TP4-BU-EV}{9{,}733}
\setnum{TTD-TP4-RS-N}{4}
\setnum{TTD-TP4-RS-E2E}{2.63}
\setnum{TTD-TP4-RS-TTFT}{0.17}
\setnum{TTD-TP4-RS-Q}{0.01}
\setnum{TTD-TP4-RS-PF}{0.15}
\setnum{TTD-TP4-RS-PCT}{6.4}
\setnum{TTD-TP4-RS-DEC}{2.46}
\setnum{TTD-TP4-RS-TPOT}{24.9}
\setnum{TTD-TP4-RS-EV}{1{,}606}
\setnum{TTD-FLT-N-N}{1}
\setnum{TTD-FLT-N-E2E}{1.95}
\setnum{TTD-FLT-N-TTFT}{0.11}
\setnum{TTD-FLT-N-Q}{0.00}
\setnum{TTD-FLT-N-PF}{0.10}
\setnum{TTD-FLT-N-PCT}{5.4}
\setnum{TTD-FLT-N-DEC}{1.85}
\setnum{TTD-FLT-N-TPOT}{15.6}
\setnum{TTD-FLT-N-EV}{6{,}398}
\setnum{TTD-FLT-S4-N}{3}
\setnum{TTD-FLT-S4-E2E}{51.89}
\setnum{TTD-FLT-S4-TTFT}{44.58}
\setnum{TTD-FLT-S4-Q}{44.25}
\setnum{TTD-FLT-S4-PF}{0.52}
\setnum{TTD-FLT-S4-PCT}{85.9}
\setnum{TTD-FLT-S4-DEC}{7.30}
\setnum{TTD-FLT-S4-TPOT}{61.6}
\setnum{TTD-FLT-S4-EV}{17{,}763}
\setnum{TTD-FLT-E2-N}{3}
\setnum{TTD-FLT-E2-E2E}{3.89}
\setnum{TTD-FLT-E2-TTFT}{0.52}
\setnum{TTD-FLT-E2-Q}{0.28}
\setnum{TTD-FLT-E2-PF}{0.26}
\setnum{TTD-FLT-E2-PCT}{13.3}
\setnum{TTD-FLT-E2-DEC}{3.37}
\setnum{TTD-FLT-E2-TPOT}{28.3}
\setnum{TTD-FLT-E2-EV}{10{,}569}
\setnum{TTD-FLT-E4-N}{3}
\setnum{TTD-FLT-E4-E2E}{97.22}
\setnum{TTD-FLT-E4-TTFT}{72.17}
\setnum{TTD-FLT-E4-Q}{70.70}
\setnum{TTD-FLT-E4-PF}{2.11}
\setnum{TTD-FLT-E4-PCT}{74.2}
\setnum{TTD-FLT-E4-DEC}{25.13}
\setnum{TTD-FLT-E4-TPOT}{206.5}
\setnum{TTD-FLT-E4-EV}{50{,}064}
\setnum{TTD-FLT-EC4-N}{3}
\setnum{TTD-FLT-EC4-E2E}{3.16}
\setnum{TTD-FLT-EC4-TTFT}{0.34}
\setnum{TTD-FLT-EC4-Q}{0.10}
\setnum{TTD-FLT-EC4-PF}{0.25}
\setnum{TTD-FLT-EC4-PCT}{10.6}
\setnum{TTD-FLT-EC4-DEC}{2.77}
\setnum{TTD-FLT-EC4-TPOT}{24.9}
\setnum{TTD-FLT-EC4-EV}{11{,}222}
\setnum{TTD-FLT-LO-N}{1}
\setnum{TTD-FLT-LO-E2E}{12.95}
\setnum{TTD-FLT-LO-TTFT}{9.17}
\setnum{TTD-FLT-LO-Q}{8.84}
\setnum{TTD-FLT-LO-PF}{0.42}
\setnum{TTD-FLT-LO-PCT}{70.8}
\setnum{TTD-FLT-LO-DEC}{3.77}
\setnum{TTD-FLT-LO-TPOT}{34.3}
\setnum{TTD-FLT-LO-EV}{16{,}838}
\setnum{TTD-FLT-G-N}{1}
\setnum{TTD-FLT-G-E2E}{34.88}
\setnum{TTD-FLT-G-TTFT}{24.96}
\setnum{TTD-FLT-G-Q}{24.13}
\setnum{TTD-FLT-G-PF}{1.11}
\setnum{TTD-FLT-G-PCT}{71.6}
\setnum{TTD-FLT-G-DEC}{9.92}
\setnum{TTD-FLT-G-TPOT}{90.7}
\setnum{TTD-FLT-G-EV}{13{,}407}
\setnum{TTD-A40-TPOTRAT}{8.5}
\setnum{TTD-TP4-PFRAT}{33.4}
\setnum{TTD-TP4-TPOTRAT}{10.1}
\setnum{TTD-FLT-TTFTRAT}{682}
\setnum{TTD-FLT-TPOTRAT}{13.2}
\setnum{RCUT-NRUNS}{12}
\setnum{RCUT-H}{11}
\setnum{RCUT-NSEEDS}{4}
\setnum{RCUT-LAGS-LO}{10}
\setnum{RCUT-LAGS-HI}{205}
\setnum{RCUT-060-BELOW}{4 of 4}
\setnum{RCUT-060-BELOWCI}{0.40, 1.00}
\setnum{RCUT-060-HITS}{3 of 4}
\setnum{RCUT-060-HITSCI}{0.19, 0.99}
\setnum{RCUT-060-HLO}{7.37}
\setnum{RCUT-060-HHI}{8.88}
\setnum{RCUT-070-BELOW}{4 of 4}
\setnum{RCUT-070-BELOWCI}{0.40, 1.00}
\setnum{RCUT-070-HITS}{2 of 4}
\setnum{RCUT-070-HITSCI}{0.07, 0.93}
\setnum{RCUT-070-HLO}{9.18}
\setnum{RCUT-070-HHI}{9.65}
\setnum{RCUT-115-POS}{4 of 4}
\setnum{RCUT-115-ABOVE}{3 of 4}
\setnum{RCUT-115-ABOVECI}{0.19, 0.99}
\setnum{RCUT-115-HITS}{0 of 4}
\setnum{HC-NRUNS}{32}
\setnum{HC-NSEEDS}{4}
\setnum{HC-NCAP}{24}
\setnum{HC-GIB}{32}
\setnum{HC-GPU-NB-HI}{4 of 4}
\setnum{HC-GPU-NB-HITPCT}{100.0\%}
\setnum{HC-GPU-NB-OUT}{3.8}
\setnum{HC-GPU-NB-SLOPE}{$-0.0001$}
\setnum{HC-GPU-NB-TOK}{642}
\setnum{HC-GPU-NB-LAT}{88.7}
\setnum{HC-GPU-NB-P95}{425}
\setnum{HC-GPU-B60-HI}{0 of 4}
\setnum{HC-GPU-B60-FAIL}{4 of 4}
\setnum{HC-GPU-B60-HITPCT}{0.0\%}
\setnum{HC-GPU-B60-OUT}{174.8}
\setnum{HC-GPU-B60-SLOPE}{$+0.0184$}
\setnum{HC-GPU-B60-TOK}{8{,}669}
\setnum{HC-GPU-B60-LAT}{1{,}843.5}
\setnum{HC-GPU-B60-P95}{4{,}519}
\setnum{HC-GPU-B200-HI}{0 of 4}
\setnum{HC-GPU-B200-HITPCT}{0.0\%}
\setnum{HC-GPU-B200-OUT}{255.0}
\setnum{HC-GPU-B200-SLOPE}{$+0.0180$}
\setnum{HC-GPU-B200-TOK}{8{,}203}
\setnum{HC-GPU-B200-LAT}{2{,}376.9}
\setnum{HC-GPU-B200-P95}{5{,}129}
\setnum{HC-GPU-CAP24-HI}{4 of 4}
\setnum{HC-GPU-CAP24-HITPCT}{100.0\%}
\setnum{HC-GPU-CAP24-OUT}{3.5}
\setnum{HC-GPU-CAP24-SLOPE}{$-0.0029$}
\setnum{HC-GPU-CAP24-TOK}{922}
\setnum{HC-GPU-CAP24-LAT}{110.7}
\setnum{HC-GPU-CAP24-P95}{500}
\setnum{HC-GPU-CAP24-WPCT}{14.5}
\setnum{HC-GPU-CAP24-WMED}{96.4}
\setnum{HC-HC-NB-HI}{4 of 4}
\setnum{HC-HC-NB-HITPCT}{100.0\%}
\setnum{HC-HC-NB-OUT}{3.6}
\setnum{HC-HC-NB-SLOPE}{$-0.0001$}
\setnum{HC-HC-NB-TOK}{642}
\setnum{HC-HC-NB-LAT}{88.5}
\setnum{HC-HC-NB-P95}{422}
\setnum{HC-HC-B60-HI}{4 of 4}
\setnum{HC-HC-B60-HITPCT}{100.0\%}
\setnum{HC-HC-B60-OUT}{3.6}
\setnum{HC-HC-B60-SLOPE}{$-0.0001$}
\setnum{HC-HC-B60-TOK}{642}
\setnum{HC-HC-B60-LAT}{89.1}
\setnum{HC-HC-B60-P95}{422}
\setnum{HC-HC-B200-HI}{0 of 4}
\setnum{HC-HC-B200-FAIL}{4 of 4}
\setnum{HC-HC-B200-HITPCT}{1.9\%}
\setnum{HC-HC-B200-OUT}{218.2}
\setnum{HC-HC-B200-SLOPE}{$+0.0165$}
\setnum{HC-HC-B200-TOK}{7{,}589}
\setnum{HC-HC-B200-LAT}{2{,}225.8}
\setnum{HC-HC-B200-P95}{4{,}970}
\setnum{HC-HC-CAP24-HI}{4 of 4}
\setnum{HC-HC-CAP24-HITPCT}{100.0\%}
\setnum{HC-HC-CAP24-OUT}{3.5}
\setnum{HC-HC-CAP24-SLOPE}{$-0.0009$}
\setnum{HC-HC-CAP24-TOK}{639}
\setnum{HC-HC-CAP24-LAT}{95.1}
\setnum{HC-HC-CAP24-P95}{440}
\setnum{HC-HC-CAP24-WPCT}{3.2}
\setnum{HC-HC-CAP24-WMED}{12.2}
\setnum{HC-B60-LATRAT}{20.7}
\setnum{HC-HC-B200CAP-RAT}{23.4}
\setnum{HC-GPU-B200CAP-RAT}{21.5}
\setnum{LIFE3PI0}{about $10\sp{-6}$}
\setnum{PRESGL0}{81}
\setnum{PREVLLMRNG}{64 to 97}
\setnum{PREVLLMN}{6}
\setnum{RTRUNS}{99}
\setnum{RTSGRUNS}{81}
\setnum{RTSGLOST}{24}
\setnum{RTSGKEPT}{57}
\setnum{RTSGSCR}{140,935}
\setnum{RTVLLOST}{6}
\setnum{RTVLPRE}{64 to 97}
\setnum{RTVLPRESUM}{473}
\setnum{RTVLPREREQ}{71,075}
\setnum{RTVLPREPCT}{0.67\%}
\setnum{RTVLPRELATE}{378}
\setnum{RTVLKEPT}{12}
\setnum{RTVLKEPTPRE}{2}
\setnum{RTNCHEAD}{143}
\setnum{SPPRIM}{3 of 3}
\setnum{SPRSTAR}{1.65}
\setnum{SPCUTLVL}{1.15}
\setnum{OPGPUTPBNMED}{0.03}
\setnum{CLBURSTTRAP}{30 of 30}
\setnum{CLNOBURSTHIT}{30 of 30}
\setnum{CLCAPHIT}{30 of 30}
\setnum{CLRESCUEREC}{9 of 9}
\setnum{CLSLOPEHELD}{23 of 30}
\setnum{CLSLOPELLAMA}{1 of 3}
\setnum{CLDEEPCUTHELD}{3 of 6}
\setnum{CLLIFE20}{0 of 5}
\setnum{CLLIFE25}{5 of 5}
\setnum{CLLIFE600}{0 of 5}
\setnum{CAPSTD}{20}
\setnum{CAPH200}{48}
\setnum{CAPOWN}{64}
\setnum{SRL300}{142}
\setnum{SRWM}{13.9794}
\setnum{SRWMAX}{99.783}
\setclause{T3SA}{in the weak sense, for the calibrated model with a unit-rate server, a gate told when a session ends and exponential tool times}
\setclause{T3SA600}{needs exponential tool times}
\setclause{T3SC8NONE}{at 150,000 and 300,000 tokens this certificate gives no count cap a rate above \lref{}}
\setclause{T3SABEST}{over the caps that certify a hit}
\setclause{LIFE2CAL}{the calibrated model, a model calibration, not an engine measurement}
\setclause{THM1POOL}{for a rate that depends on the number of running requests, the thresholds depend on the pool (a band: Theorem\nobreakspace{}$1'$, App.\nobreakspace{}\psref{A:sec-arch})}

%% file: sections/lean/leanmacros.tex
\DeclareRobustCommand{\supp}[1]{\ref{#1}}
\newcommand{\twin}[1]{}
\newcommand{\twinproved}[1]{}

\newcommand{\psref}[1]{\ref{#1}}

%% file: sections/preprint_front.tex
\hypersetup{pdfsubject={Preprint},pdfauthor={Akshat Valse, Mahdi Samani, Ali Jannesari}}

\newcommand{\nvauthorblock}{%
  \vskip 0.05in
  \begin{center}
  \begin{tabular}{@{}c@{\hspace{2.2em}}c@{\hspace{2.2em}}c@{}}
    \textbf{Akshat Valse} & \textbf{Mahdi Samani} & \textbf{Ali Jannesari}\\[2pt]
    Department of Computer Science & Department of Computer Science & Department of Computer Science\\
    Iowa State University & Iowa State University & Iowa State University\\
    \texttt{avalse@iastate.edu} & \texttt{msamani@iastate.edu} & \texttt{jannesar@iastate.edu}
  \end{tabular}
  \end{center}%
}

\makeatletter
\newcommand{\nvnotice}{\global\icml@noticeprintedtrue}
\makeatother

%% file: sections/abstract.tex
An LLM server can sustain a high arrival rate while agents reuse cached prefixes. Can it sustain that rate indefinitely? We study a queue with Poisson session arrivals, bounded turn counts, finite-mean tool waits, positive service costs and constant aggregate speed when busy. Under greedy first-come, first-served admission with least-recently-used eviction of private whole contexts, every feasible finite cache has the same stability boundary as a server that recomputes every prefix. Below it the system empties repeatedly. Above it, even without an injected burst, follow-up hits eventually cease almost surely and the backlog grows at least linearly. Cache size still matters over finite horizons. On an A100 at $\num{POOLRATE}$ times the cache-off reference rate, all five runs lost reuse within eight hours with a 300,000-token pool. With twice the space, all five matched runs retained reuse. We derive a sufficient stability bound for a session cap under processor sharing. In engine tests, caps preserved reuse but sometimes imposed long admission waits.

%% file: sections/sec1.tex
\section{Introduction}\label{sec:intro}

An agent calls a tool and returns with the conversation plus the tool's reply. If the server still holds the conversation's key and value tensors, it needs to process only the new tokens. In our calibrated model, reusing every returning prefix would support \num{CNWHINVN} times the arrival rate that full recomputation allows. How much of this gain can an operator count on when accepting new sessions?

A short test can give the wrong answer. In Fig.~\ref{fig:life}b, one A100 run still reuses prefixes after two hours and loses them in the fourth hour, with no change in the arrival rate. Doubling the cache keeps the same arrival plan healthy through eight hours. Does a larger cache change the stability boundary, or can it simply delay failure?

\input{floats/fig_life}
\input{floats/box_terms}

\paragraph{From vulnerability to eventual loss.}
A surge can leave a prefix cache cold long after demand subsides~\citep{lu2026cachetrap,huang2026bursts,dai2026salt}. The fluid model of \citet{lu2026cachetrap} explains how a surge can push the session population past an unstable equilibrium. We ask whether an initially empty queue can cross into permanent hit loss under stationary arrivals alone.

Consider a returning request. Before it can enter service, older requests can occupy the space its prefix needs. A miss adds work, which lengthens the queue and exposes later prefixes to eviction. We turn this feedback into a sufficient condition for a miss at the instant the request is sent. Once enough other requests are ahead, a miss is unavoidable under greedy first-come, first-served (FCFS) admission and least-recently-used (LRU) eviction. Above the all-miss capacity, fluctuations in Poisson arrivals eventually sustain this condition forever, almost surely, under the assumptions of Theorem~\ref{thm:threshold}.

\paragraph{What to measure.}
The theorem makes a claim about infinite time. On serving engines we measure time to collapse under stationary arrivals and use a forced surge to study the low-reuse regime on demand. Cutting arrivals after the surge lets us compare backlog drift with independently measured service capacity (Sec.~\ref{sec:engines}). A shrinking queue need not regain hits within the run. Likewise, a gate that keeps hits high can leave users waiting outside the engine (Sec.~\ref{sec:cap}). Figure~\ref{fig:regimes} contrasts the exact threshold for greedy admission with a sufficient bound for a gate that limits active sessions.
\input{floats/fig_regimes}

\ifdefined\nvpreprint
\paragraph{Note.} This paper supersedes and extends an earlier technical report of 6 November 2026~\citep{valse2026trap}, which introduced the burst-collapse benchmark, the all-miss drain threshold, and lossless session-cap rescue.
\fi

%% file: floats/fig_life.tex
\begin{figure}[t]
  \centering
  \includegraphics[width=\columnwidth]{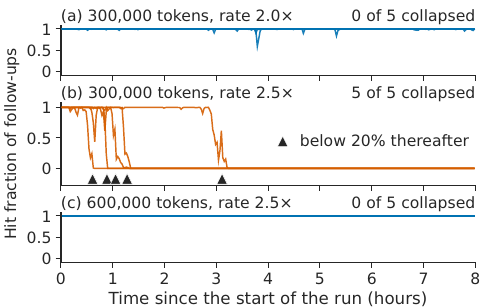}
  \caption{\textbf{Loss of reuse without a burst.} Each curve shows one A100 run starting empty. At $2.5\,\lref$ the same five arrival plans collapse at 300k tokens (b) and sustain reuse at 600k (c). Triangles mark the first 100\,s bin from which the hit fraction stays below 20\% through run end.}\label{fig:life}
\end{figure}

%% file: floats/box_terms.tex
\begin{statementbox}[t]
\fbox{\begin{minipage}{\dimexpr\columnwidth-2\fboxsep-2\fboxrule\relax}
\small
\textbf{Reference rate \lref.} Cache-off turn throughput at 32 closed-loop sessions divided by mean turns per session. On the default A100, $\lref=\num{LREFDEF3}$ sessions/s.
\par\textbf{Model boundary $\lambda_c$.} Capacity if every turn misses. On engines we estimate this separately at high concurrency as $\hat\mu_*\lref$ (Table~\ref{tab:predmeas}).
\par\textbf{Hit.} A follow-up reuses more than half its prompt tokens. A first turn counts as a miss.
\par\textbf{Collapse.} Fewer than 20\% of follow-ups hit over the final 3,000\,s.
\par\textbf{High-hit regime.} Over the final 300\,s, hits exceed 80\% of all turns and the mean number of outstanding requests plus gated sessions is below 20. Recovery ends in this regime after collapse.
\par\textbf{Burst.} By default, 200 extra sessions arrive in $[1{,}200,1{,}260)$\,s.
\par\textbf{Cap $n$.} An entry gate queues arrivals while $n$ sessions are active, including sessions waiting for tools.
\par\textbf{On-time goodput.} Count arrivals whose completion time from scheduled arrival, less tool waits, is within twice the no-burst p95 (\num{BSTB} at $\num{BSTRATE}\,\lref$).
\end{minipage}}
\caption{Model quantities and engine measurements.}\label{box:terms}
\end{statementbox}

%% file: floats/fig_regimes.tex
\begin{figure}[t]
  \centering
  \includegraphics[width=\columnwidth]{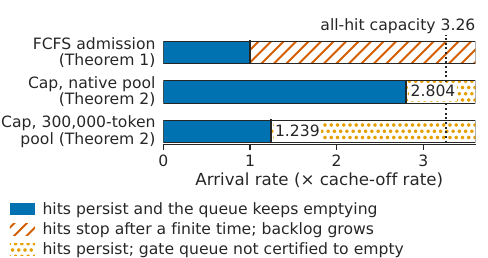}
  \caption{Arrival rates in the calibrated model. Greedy FCFS has an exact stability boundary at \lref{} (Theorem~\ref{thm:threshold}). With processor sharing, a pool-sized cap preserves a positive hit share at every positive rate. The gate empties repeatedly below the sufficient bound in Table~\ref{tab:capcert} (Theorem~\ref{thm:capmain}).}\label{fig:regimes}
\end{figure}

%% file: sections/sec2.tex
\section{Setting}\label{sec:setting}\label{sec:terms}\label{sec:symbols}

\paragraph{Workloads.}
Sessions arrive as a Poisson process. Each synthetic session starts with 2,000 random token IDs. Each follow-up appends the previous 100 greedily decoded tokens and 550 fresh random IDs. Sessions have independent prefixes, exponential tool waits of mean 5\,s and geometric turn counts with parameter $\num{GBMODHBAR}$, capped at \num{GBMODK}. We also replay turn counts, prompt and output lengths and tool times from \num{TRTSESS} mini-SWE-agent trajectories on SWE-bench Verified, and test sessions sharing an 8,000-token prefix (App.~\ref{appK:workload}).

\paragraph{Platforms.}
We use FCFS scheduling unless stated otherwise. The default is Qwen2.5-7B-Instruct~\citep{qwen2024qwen25} on SGLang 0.5.22~\citep{zheng2024sglang} with one A100 80\,GB GPU and a 300,000-token key-value (KV) pool. We vary pool size, GPU (48\,GB A40 and H200), engine (vLLM 0.32.0~\citep{kwon2023vllm}) and model (Llama-3.1-8B-Instruct~\citep{grattafiori2024llama3} and Qwen2.5-32B). The 32B model uses tensor parallelism across four 40\,GB A100s. The routing study uses four independent 7B replicas (App.~\ref{app:engmethods}).

\paragraph{Matched tests.}
We normalize rates by each platform's cache-off throughput \lref{} (Box~\ref{box:terms}). For a given seed, burst tests reuse the same base session plan across 8,700\,s runs with no burst, with an uncapped burst and with a capped burst. Replay uses \num{TRTBURSTN} extra sessions. Unless stated otherwise, we set the empirical cap to the smallest closed-loop concurrency reaching 95\% of peak cache-on throughput (\num{CAPSTD} by default). The model cap $n^*$ has a different construction (Sec.~\ref{sec:cap}).

\paragraph{Rate cuts.}
After collapse we lower arrivals at 2,400\,s. A twelve-hour run thus observes 11\,h 20\,min after the cut. We classify a fine cut as \emph{below} if hits return or the slope of unfinished session count is below $-\delta$, \emph{above} if hits stay low and the slope exceeds $\delta$, and \emph{undecided} otherwise. In sessions/s we use $\delta=0.0005$ on A100 and scale it by $\lref/0.071534$ on A40. We report hit return separately. In A100 fine cuts, a sustained sequence of 60\,s bins with high follow-up hits can qualify even before the queue is short (App.~\ref{app:cutprotocol}).

%% file: sections/sec5.tex
\section{A Stability Limit for Prefix-Cached Queues}\label{sec:model}

\phantomsection\label{sec5:model}
We model a single queue. The requests ahead of a returning turn can evict its context and increase its service cost.
\begin{definition}[Prefix-cached session queue]\label{def:modelK}
\emph{Sessions.} Sessions arrive as a Poisson process of rate $\lambda$. The initial state is any finite state, and finitely many extra sessions may arrive at fixed times (a burst). A session has a random number $T\le K$ of turns, for a fixed $K$, i.i.d.\ across sessions, and waits an i.i.d.\ tool time of finite mean between turns.
\emph{Work.} Turn $k$ needs work $c^m_k$ if it misses and $c^h_k$ if it hits, with $0<c^h_k\le c^m_k$. Turn~1 always misses, so we set $c^h_1=c^m_1$.
\emph{Pool.} A pool of $\poolM$ tokens holds a reservation for every running request and at most one idle entry per session, left by its last completed turn. Reservations are positive, do not shrink from turn to turn, and each fits in $\poolM$ on its own. An entry's size lies between $x_{\min}>0$ and its turn's reservation.
\emph{Admission and eviction.} Requests wait in one FCFS queue. The oldest enters as soon as its reservation fits, evicting idle entries in order of insertion, oldest first. A hit removes the session's entry and the completed turn inserts a new one, so this order is least recently used (LRU). A follow-up hits if and only if its session's entry is still in the pool when it enters. The last entry of a finished session stays until it is evicted (\emph{keep mode}) or leaves at once (\emph{free mode}).
\emph{Server.} Service rates may depend on the past and on independent server randomness. Arrivals, turn counts, sizes, tool times and server randomness are mutually independent.
We write $\outreq(t)$ for the number of outstanding requests at time $t$ and $\Wmax=\sum_{k\le K}c^m_k$ for the largest all-miss work of one session. Definition~\ref{A:modelK} in App.~\ref{A:sec-model} gives the full construction.
\end{definition}

\par\skip0=\lastskip\vskip-\skip0\phantomsection\label{sec:threshold}\vskip\skip0
\input{sections/thm_threshold}

\paragraph{Why the upper side needs a cache argument.}
Below $\lambda_c$, even the all-miss workload leaves slack. Repeated empty periods allow isolated sessions to reuse their prefixes. Above $\lambda_c$, that workload alone tells us little. The queue can sustain many hits for hours. In the calibrated processor-sharing model started from the stationary all-hit law, the mean time to the last hit's send is at least \num{TMLOWH135}\,h at $1.35\,\lref$ and \num{TMLOWH165}\,h at $1.65\,\lref$ (App.~\ref{app:time}).

\paragraph{Proof idea.}\label{sec5:sketch} Rates may depend on the whole past and tool times are general, so the proof couples sample paths instead of analyzing a Markov chain. Part~(ii) in keep mode takes three steps (App.~\ref{app:model}).
\emph{Miss certificate.} The key is to count requests at the time a follow-up is sent, although the hit decision comes later at admission. Let session $i$ send a follow-up at time $s$, and let $\mathrm{Out}_{-i}(s)$ be the requests of other sessions sent before $s$ and still outstanding, $x_q$ the size of the context that request $q$ caches, and $x_i(s)$ the size of $i$'s entry. In keep mode the follow-up misses whenever
\begin{equation}\label{sec5:eq-miss}
\sum_{q\in\mathrm{Out}_{-i}(s)}x_q\;+\;x_i(s)\;>\;\poolM .
\end{equation}
Under FCFS every request in $\mathrm{Out}_{-i}(s)$ enters the pool before $i$'s follow-up, and what it holds there is newer than $i$'s entry. If that entry survived until the follow-up entered, all of those contexts would be in the pool with it, which~\eqref{sec5:eq-miss} rules out (the stack property of LRU~\citep{mattson1970evaluation}; Lemma~\ref{A:ST-A2b}).
\emph{Coupling.} Compare the system with a copy in which every follow-up sent after a time $t_0$ misses. Every entry has size at least $x_{\min}$, so~\eqref{sec5:eq-miss} holds whenever it holds with $x_{\min}$ in place of each $x_q$, and for as long as the condition with $x_{\min}$ holds at every send after $t_0$ the two systems evolve identically (Lemma~\ref{A:UI-LemCpp}).
\emph{Drift.} Above $\lambda_c$ the all-miss copy has positive drift. Started from a deep enough backlog, once the burst and the initially open tool calls clear, it keeps~\eqref{sec5:eq-miss} true forever with conditional probability at least $1/2$ (Lemma~\ref{A:UI-LemEfminf}). A conditional Borel-Cantelli argument shows that Poisson arrivals produce such a backlog infinitely often, and L\'evy's upward theorem then shows that one attempt succeeds almost surely (Proposition~\ref{A:UI-St2}). Bounding each session's work by $\Wmax$ gives the growth rate (Corollary~\ref{A:UI-St3}). Appendix~\ref{FM:sec} treats free mode.

\paragraph{Scope.}\label{sec5:time}
Theorem~\ref{thm:threshold} gives no collapse deadline. The argument without a burst uses Poisson fluctuations and does not apply to a closed client population. Appendix~\ref{A:sec-model} allows admission delays under saturation and progress conditions. In the extensions, partial reuse preserves the boundary and a common prefix changes it to the all-miss capacity with that prefix cached (App.~\ref{PP:sec}). With vLLM-style preemption and re-entry in keep mode, part~(ii) holds for first-admission hits, but preemption can destabilize a queue even below $\lambda_c$ (App.~\ref{PE:sec}). Reordering the waiting queue falls outside \textsc{Greedy}. Appendices~\ref{BU:sec} and~\ref{RCV:sec} give finite-time results under additional assumptions.

\paragraph{From model to engine.}\label{sec:mapping}\label{conv:units}\label{sec5:example}
In the calibrated model $\mustar=1$ and mean all-miss work $W_m=\num{SRWM3}$\,s gives $\lmiss=1/W_m=\lref$ (App.~\ref{appC1:proxy}). Each context holds at least 2,100 tokens. Thus 142 other outstanding requests plus the returning context need at least 300,300 tokens, forcing a miss in a 300,000-token pool in keep mode. On engines we measure the deep-queue throughput $\hat\mu_*\lref$ separately. Batching can make $\hat\mu_*$ depend on pool size. We use this throughput as a benchmark for rate cuts.

%% file: sections/thm_threshold.tex
\begingroup
\renewcommand{\thetheorem}{1}\renewcommand{\theHtheorem}{main.1}%
\begin{theorem}[All-miss stability boundary]\label{thm:threshold}
Assume:
\begin{description}[leftmargin=0.8em,itemsep=0pt,parsep=0pt,topsep=1pt,font=\normalfont]
\item[\textsc{Model}:] the queueing system of Definition~\ref{def:modelK};
\item[\textsc{Greedy}:] first-come, first-served admission without skipping or capping, so the oldest waiting request enters as soon as its reservation fits beside running requests;
\item[\textsc{Speed}:] whenever at least one request runs, total service rate equals \mustar, allocated by any non-anticipating rule (e.g., processor sharing).
\end{description}
Let $G_k=P(T\ge k)$ and define
\begin{equation}\label{sec5:eq-boundary}
\lambda_c=\mustar\lmiss,\qquad \lmiss=\Big(\sum_{k\ge1}G_k\,c^m_k\Big)^{-1}.
\end{equation}
Starting from any finite initial state:
\begin{enumerate}[leftmargin=1.5em,itemsep=1pt,parsep=0pt,partopsep=0pt,topsep=1pt,label=(\roman*)]
\item If $\lambda<\lambda_c$, then in either retention mode, almost surely, the system is empty a positive fraction of time; if moreover $G_2=P(T\ge2)>0$ for a fresh session, a positive fraction of follow-ups hit.
\item If $\lambda>\lambda_c$, then in either mode almost surely there exists a finite random time after which no newly sent follow-up hits, and the queue grows at least linearly:
\[
\liminf_{t\to\infty}\frac{\outreq(t)}t\ \ge\ \frac{\lambda-\lambda_c}{\lmiss\Wmax}.
\]
\end{enumerate}
\end{theorem}
\endgroup
\addtocounter{theorem}{-1}%
The critical case $\lambda=\lambda_c$ remains open. For $G_2=0$ every fresh session is a single miss, so the fixed-speed upper side follows by counting completions (App.~\ref{A:singleturn}). Appendix~\ref{app:model} gives the multi-turn result under more general saturation conditions. Part~(i) also needs a positive minimum busy rate and admission of the head when idle.

%% file: sections/sec4.tex
\section{Testing the Stability Prediction on Engines}\label{sec:engines}\label{sec:trace}

\subsection{Collapse and Its Cost}\label{sec:twostates}\label{sec:lifetime}\label{sec:onset}
\input{floats/tab_outcomes}
\input{floats/fig_pair}

\paragraph{Stationary arrivals.}
Theorem~\ref{thm:threshold}(ii) predicts eventual loss even from an empty queue. A finite test can measure how long hits persist. At $\num{POOLRATE}\,\lref$ without an injected burst, all five A100 runs with a 300k-token pool collapsed between 2,200 and 11,200\,s (Fig.~\ref{fig:life}). With 600k tokens the same five arrival plans retained reuse through eight hours. Those five times to collapse are right-censored. Across seven pool sizes, survival generally increased with capacity, with reversals on individual seeds (App.~\ref{app:collapse}).

\paragraph{Matched bursts.}\label{sec:sharedprefix}
Adding one minute of arrivals to the same base plan can leave a growing queue long after the burst ends (Fig.~\ref{fig:pair}). Across five single-GPU setups and two rates each, \num{CLBURSTTRAP} burst runs collapsed and \num{CLNOBURSTHIT} no-burst runs ended in the high-hit regime (Table~\ref{tab:outcomes}). Backlog grew faster than half the excess arrival rate over \lref{} in \num{CLSLOPEHELD} burst runs. On four GPUs, the 32B model lost follow-up hits in all \num{CELLBBURSTN} burst runs. Only \num{CELLBTRAPN} passed the growth test (App.~\ref{app:limits}). On SWE-bench replay, \num{TRTNOBURST} no-burst runs kept hits. The remaining run ended with no hits and was undecided by the joint test. Appendix~\ref{app:collapse} varies the burst size and duration, prefix sharing and scheduling.

\paragraph{User and engine costs.}
For sessions arriving in $[\num{SC-WLO},\num{SC-WHI})$\,s, the uncapped burst median was at least \num{SC-RLLO} times the capped median, including admission wait, in \num{SC-NFIN} of \num{SC-NROWS} setup-rate pairs with finite upper bounds. In the other \num{SC-NNEVERW} pairs over half remained unfinished. Uncapped bursts incurred \num{SC-KRLO} to \num{SC-KRHI} times as many uncached tokens per request (Table~\ref{appH:tab-cost}). On A40 7B and four-GPU 32B, queueing accounted for an estimated 98.6\% of server time to first token after the one-minute burst (median of per-run ratios from separate histograms, Table~\ref{appH:tab-ttft}).

\subsection{When Does the Backlog Shrink?}\label{sec:wheredrain}
\input{floats/fig_boundary}
\input{floats/tab_predmeas}

Starting from a collapsed engine, we reduce arrivals and ask whether throughput with little reuse predicts the sign of backlog drift. This tests a different prediction from Fig.~\ref{fig:life}, where runs start empty. On synthetic traffic, SGLang and vLLM recovered after every cut to $0.80\,\lref$ or lower and stayed collapsed at $1.15\,\lref$ (Fig.~\ref{fig:boundaryfull}).

\paragraph{Independent throughput measurement.}
On the default A100, almost no follow-ups hit in deep closed-loop runs with caching enabled. We weight completed prompts and outputs by their service costs and adjust for the prompt mix (App.~\ref{app:cuts}). This normalized work rate at \num{SATNLO} and \num{SATNHI} sessions differed by \num{SATD} \num{SATDCI} in units of \lref{}. Pooling \num{SATRUNS} runs gives $\hat\mu_*=\num{SATXSTAR}$ (95\% interval \num{SATXSTARCI}). At \num{SATNHI} sessions the cache-on minus cache-off difference was compatible with zero (Table~\ref{tab:predmeas}). Averages across runs cannot establish constant service speed along a sample path.

\paragraph{Crossover and uncertainty.}
We ran 24 twelve-hour cuts at five nominal rates from $0.90$ to $1.10\,\lref$. The realized load weights each planned post-cut arrival by its predicted all-miss work, including any work left at shutdown (App.~\ref{app:cutprotocol}). This load differed from nominal by up to 6.02\%. We fit Firth logistic regression on realized loads for the \num{FINEL3N} decided runs. The fitted probability of an \emph{above} label reaches 50\% at $\num{FINEL4C}\,\lref$. The nominal 95\% profile interval \num{FINEL4CI} assumes independent runs, although six seeds recur across rates. Omitting one seed at a time shifts the center by at most $\num{FINELOOMAXD}\,\lref$. The undecided run received $\num{FINEL4OUTLOAD}\,\lref$ (Table~\ref{tab:individual_fine}).

A separate linear fit on \num{FINEKN} runs without hit return crosses zero at $\num{FINEKX0}\,\lref$ (Fieller interval \num{FINEKFIELLER}). Both crossover intervals overlap the throughput interval, but only the profile interval contains $\hat\mu_*$. The model fares worse on the magnitude of drift. The fitted slope is \num{FINEK1R} of the fixed-rate prediction (nominal 95\% interval \num{FINEK1CI}), missing the target range of $[0.70,1.30]$ for the point estimate (Table~\ref{appI:tab-fine}).

The data cannot distinguish the 32-session reference from deep-queue throughput as a predictor of the crossover. Individual outcomes overlap. Backlogs grew at received loads 0.9925 and 0.9970 and shrank without hit return at 1.0072 and 1.0353, all in units of \lref{}.

\paragraph{Drainage and hit return.}
At nominal $0.95\,\lref$, \num{FINEP095BELOW} backlogs shrank, yet hits returned in only \num{FINEP095HITS} by run end (Fig.~\ref{fig:boundary}). At $0.90\,\lref$, hits returned in \num{FINEP090HITS}. On A100 replay, the backlog shrank in \num{TRTCUT80} cuts to $0.80\,\lref$, with hits back in \num{TRTCUT80HITS} (Table~\ref{appI:tab-trace}). A falling backlog can therefore coexist with hours of poor reuse. The crossover provides no recovery deadline.

On A40 at 300k tokens, the throughput measurements did not establish saturation and the fitted crossover was about $0.04\,\lref$ above the deep-queue estimate. At 200k only \num{T5BL3BELOW} cuts were classed below. The native A100 pool also lacks a resolved boundary (App.~\ref{app:cuts}). Across the three cells in Table~\ref{tab:predmeas}, backlog grew in all 23 decided runs receiving more than $1.04\,\lref$.

%% file: floats/tab_outcomes.tex
\begin{table}[t]
\caption{Burst tests ($k$ of $N$ runs, blanks untested). Collapse counts hit loss alone. No-burst and capped columns count runs ending in the high-hit regime.}\label{tab:outcomes}
\centering\small
\setlength{\tabcolsep}{2.5pt}
\begin{tabular}{@{}llccc@{}}
\toprule
 & Rate & Burst: & No burst: & Capped:\\
Configuration & ($\times\lref$) & collapsed & high-hit & high-hit\\
\midrule
Five setups$^a$ & 1.35 to 4.0 & \num{CLBURSTTRAP} & \num{CLNOBURSTHIT} & \num{CLCAPHIT}\\
Ten fresh seeds & \num{SEEDSRATE} & \num{SEEDSBURSTTRAP} & \num{SEEDSNOBURSTGOOD} & \\
A40, 300,000 tokens & \num{T1A40HRATE} & \num{T1A40HB1} & \num{T1A40HNB} & \\
 & \num{T1A40RATE} & \num{T1A40B1} & \num{T1A40NB} & \\
Shared prefix & \num{SPRSTAR} & \num{SPPRIM} & \num{SPPRIM} & \num{SPPRIM}\\
SWE-bench replay & \num{TRTR} & \num{TRTBURST} & \num{TRTNOBURST}$^b$ & \num{TRTCAP}\\
32B, four GPUs$^c$ & \num{CELLBRATEONE} & 4 of 4 & \num{CELLBNBONE} & \num{CELLBCRONE}\\
 & \num{CELLBRATETWO} & 4 of 4 & \num{CELLBNBTWO} & \num{CELLBCRTWO}\\
\bottomrule
\end{tabular}
\par\raggedright\footnotesize $^a$Default, vLLM and Llama-3.1-8B at 1.35 and 1.65 (cap \num{CAPSTD}); H200 with a 600,000-token pool at 1.5 and 2.0 (cap \num{CAPH200}); native pool at 2.5 and 4.0 (cap \num{CAPOWN}); \num{CLCELLK} in each of the ten cells. $^b$The fourth run was undecided and ended with no hits. $^c$On 32B, \num{CELLBBTONE} and \num{CELLBBTTWO} also passed the growth threshold, respectively. Caps: \num{CAPSTD} (shared prefix), \num{TRTNCAP} (replay), \num{CELLBNCAP} (32B).
\end{table}

%% file: floats/fig_pair.tex
\begin{figure}[t]
  \centering
  \includegraphics[width=\columnwidth]{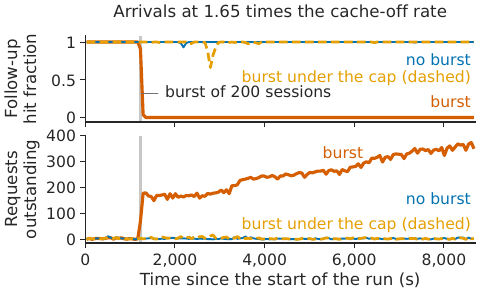}
  \caption{Matched runs at $1.65\,\lref$ on the default platform (seed 0; 60\,s bins). A one-minute burst of 200 sessions drives the hit fraction of follow-ups to zero, and outstanding requests then grow until the run ends. Without the burst, or with it under a session cap, hits stay high and few requests are outstanding.}\label{fig:pair}
\end{figure}

%% file: floats/fig_boundary.tex
\begin{figure}[t]
  \centering
  \includegraphics[width=\columnwidth]{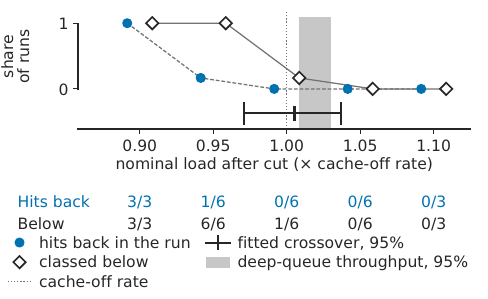}
  \caption{Twelve-hour cuts on the default platform. The two rows give counts by nominal load. Runs with returning hits also count as below. The bar shows the fitted crossover using received loads. The grey band shows deep-queue throughput $\hat\mu_*\lref$. Intervals are nominal 95\% (Table~\ref{tab:predmeas}).}\label{fig:boundary}
\end{figure}

%% file: floats/tab_predmeas.tex
\begin{table}[t]
\caption{Deep-queue throughput and the crossover in backlog drift, in multiples of each platform's \lref{}. Brackets give nominal 95\% intervals. Counts omit undecided runs. The A40 200k row gives observed endpoints.}\label{tab:predmeas}
\centering\small
\setlength{\tabcolsep}{4pt}
\begin{tabular}{@{}lccc@{}}
\toprule
Platform, & Deep-queue & Crossover & Runs below,\\
pool (tokens) & throughput & from cuts & above\\
\midrule
A100, 300,000 & \num{SATXSTAR}$^a$ & \num{FINEL4C} & \num{FINEL3BELOW}, \num{FINEL3ABOVE}\\
 & \num{SATXSTARCI} & \num{FINEL4CI} & \\
A40, 300,000 & \num{DCALC1XSTAR}$^b$ & \num{T5AFIRTHC} & \num{T5AL3BELOW}, \num{T5AL3ABOVE}\\
 & [\num{DCALC1XLO}, \num{DCALC1XHI}] & \num{T5AFIRTHCI} & \\
A40, 200,000 & \num{DCALC3XSTAR}$^b$ & \num{T5BMAXBELOW} to \num{T5BMINABOVE}$^c$ & \num{T5BL3BELOW}, \num{T5BL3ABOVE}\\
 & [\num{DCALC3XLO}, \num{DCALC3XHI}] & & \\
\bottomrule
\end{tabular}
\par\raggedright\footnotesize $^a$Caching on, with \num{SATNLO} and \num{SATNHI} sessions in the loop (\num{SATRUNS} runs); at \num{SATNHI}, caching on minus caching off is \num{SATDD} \num{SATDDCI}. $^b$Caching off, \num{SATNHI} sessions (\num{DCALC1XK} and \num{DCALC3XK} runs); whether throughput is flat in queue depth was not established. $^c$No fit: the backlog shrank in the two decided runs that received up to $\num{T5BMAXBELOW}\,\lref$ and grew in the \num{T5BL3ABOVE} that received $\num{T5BMINABOVE}\,\lref$ or more.
\end{table}

%% file: sections/sec_cap.tex
\section{Admission Control That Keeps the Cache}\label{sec:cap}

Theorem~\ref{thm:threshold} lets every arrival send immediately. A gate that limits active sessions can protect idle prefixes during tool calls and sustain rates above the all-miss boundary.

\subsection{A Pool-Sized Session Cap}
We work in the calibrated default model (Sec.~\ref{sec:mapping}), with a server of total rate at most one and rates in multiples of \lref{}. Let $W_h$ be the mean work of a session whose follow-ups all hit and $D$ its mean total tool time. A cap $n$ \emph{leaves follow-up room} if $\poolM$ holds $n-1$ contexts of maximum size plus the smallest context that a completed turn leaves.

\begingroup
\renewcommand{\thetheorem}{2}\renewcommand{\theHtheorem}{main.2}%
\begin{theorem}[Pool-sized lossless session cap]\label{thm:capmain}
Take the calibrated model in keep mode, with turn-indexed sizes and costs, i.i.d.\ exponential tool times of mean 5\,s (initial residuals included), and an FCFS gate that is notified when a session finishes. For a cap $n$ let $\lambda_B(n)=\big(W_h+\bar m_n+D/(n\beta_n)\big)^{-1}$, where $\bar m_n\ge0$ bounds the mean extra work per session from misses and $D/(n\beta_n)$ bounds the time per session that the server idles while all $n$ active sessions wait for tools; $\beta_n\in[1,n]$ is a lower bound on the mean number of follow-ups sent between two such periods (Eq.~\eqref{appC1:beta} in App.~\ref{appC1:t3s}). $\bar m_n$ and $\beta_n$ are computed in finitely many steps from $\poolM$, the size and cost schedules, the turn law and the mean tool time (App.~\ref{appS:sec}). For each pool of Table~\ref{tab:capcert}, let $n^*$ maximize $\lambda_B(n)$ over the caps that leave follow-up room, and start from any finite state with no more active sessions than the cap.
\begin{enumerate}[leftmargin=1.5em,itemsep=1pt,parsep=0pt,partopsep=0pt,topsep=1pt,label=(\roman*)]
\item Under unit-rate processor sharing with cap $n^*$, at every $\lambda>0$ the long-run share of follow-ups that hit is almost surely at least the ``hits at least'' entry of Table~\ref{tab:capcert}. That entry is positive, so hits are never lost for good. If also $\lambda<\lambda_B(n^*)$, the gate queue returns to empty infinitely often almost surely. At late times the conditional mean time to next empty is at most linear in one plus queue length. The conditioning history reveals waiting sessions' turn counts only at gate admission.
\item Below each ``unit-rate server'' rate of Table~\ref{tab:capcert}, the gate queue under the cap listed beside it returns to empty infinitely often, almost surely, for every non-anticipating server whose total rate is $1$ while busy and that admits the head request when idle.
\end{enumerate}
\end{theorem}
\endgroup
\addtocounter{theorem}{-1}%
\IfFileExists{floats/tab_capcert.tex}{\input{floats/tab_capcert}}{}

\paragraph{How much does the gate buy?}
At the native pool size, processor sharing certifies $\num{CSRB956}\,\lref$, compared with an all-hit capacity of $\num{CNWHINVN}\,\lref$. At 300k tokens the bound falls to $\num{CSRB300}\,\lref$ and at 150k it falls below \lref{} (Proposition~\ref{appS:prop-limits}). Above $\lambda_B(n^*)$ the hit floor still holds under processor sharing, but the gate might grow. Indeed, the throughput of $n$ active sessions cannot exceed $n/(D+W_h)$~\citep{denning1978operational}. At $1.65\,\lref$ every $n\le\num{CSNFAIL165}$ overloads the gate in this model.

A lossless policy sustaining rates above $\lambda_c$ must save work on enough follow-ups (Theorem~\ref{appN:thm-work}). It can still allow unbounded peaks in concurrency (App.~\ref{appN:peaks}).

\paragraph{From prevention to rescue.}
An entry cap leaves existing sessions active. A pausing gate can also park them between turns and serve them ahead of new arrivals. Under processor sharing this reduces concurrency to $n$ in finite mean time and eventually completes every parked session. Below $\lambda_B(n)$ the gate releases in finite mean time (Proposition~\ref{appS:prop-rescue}). Above $\lambda_c$, keeping it off after release eventually loses reuse almost surely (Remark~\ref{appS:rem-rescue}).

\subsection{Controls on Engines}\label{sec4:cap}\label{sec:remedies}
\input{floats/tab_base}

\paragraph{Prevention.}
At $\num{BSTRATE}\,\lref$ seven controls limited concurrency and ended in the high-hit regime on all four seeds (Table~\ref{tab:base}). Both time-to-live (TTL) pins and the uncontrolled engine collapsed on every seed. The split persisted at $\num{BS135RATE}\,\lref$ (Table~\ref{appI:tab-base}).

The service objective separates the seven controls. At $\num{BSTRATE}\,\lref$, shedding at \num{BSTCAPN} active sessions delivered the most on-time completions, even counting rejections as misses. It refused \num{BSTSHEDREF} of arrivals. Without refusals, between-turn parking~\citep{huang2026bursts} averaged \num{BSTPARKGOOD} on-time completions, compared with \num{BSTCAPGOOD} for the entry cap. This deadline includes time waiting outside the engine and excludes tool time (Box~\ref{box:terms}).

\paragraph{Rescue.}
We turned on controls \num{RESC2TONAFTER} after the burst ended at $\num{RESC2RATE}\,\lref$. A pausing cap and between-turn parking each restored the high-hit regime on all ten seeds. A gate based on free memory and recent hits regulated entry alone. It restored hits on all ten but left a queue at the gate in \num{RESC2HEADROOMOWNNEI}. Appendix~\ref{app:policies} reports results on A40 and four-GPU 32B (Fig.~\ref{fig:trajectories}b).

\paragraph{Adding memory.}
On A40 at $1.65\,\lref$, adding a \num{HC-GIB}\,GiB host-memory tier (HiCache) absorbed a 60-session burst that collapsed \num{HC-GPU-B60-FAIL} GPU-only runs. With 200 extra sessions, HiCache alone collapsed in \num{HC-HC-B200-FAIL} runs. Adding a cap of \num{HC-NCAP} maintained high hits in \num{HC-HC-CAP24-HI} (Table~\ref{appI:tab-hicache}).
\input{floats/fig_trajectories}

\subsection{Does a Gate Help Across Replicas?}
We sent \num{FLTBURSTBIG} extra coding sessions to one of four A100 replicas serving mixed traffic at $1.35\,\lref$ each (Fig.~\ref{fig:trajectories}a). Sticky routing confined hit loss to that replica. Escape routing lets a returning turn move to a less congested replica. With escape, all four lost reuse on each seed. Applying the same escape thresholds with a cap of \num{FLTNCAP} per replica kept hit shares above 80\% on all four. Here we score successful follow-ups that stayed on the same replica in the final 300\,s. The arrival plans match within each seed, although synthetic token draws can differ. A capped move needs a free slot at its destination. All 792 successful moves in uncapped runs missed, but this comparison cannot isolate their effect (App.~\ref{app:fleet}).

\paragraph{What did arrivals experience?}
We matched \num{FLTD-NARR} base arrivals in $[3{,}000,7{,}000)$\,s per policy across three seeds. Time runs from scheduled arrival through final completion, including tool and gate waits. With escape routing, the median of the three seed medians fell from \num{FLTC-E4-TALL} to \num{FLTC-EC4-TALL}\,s with the cap. Unfinished sessions fell from 773 to zero in this window. Assigning unfinished sessions their elapsed time at shutdown or infinity gives the same medians. The gate held \num{FLTC-EC4-GATEPCT}\% of these arrivals for over 1\,s. Among them the median wait was \num{FLTC-EC4-GATEMED}\,s, again taking the median across seeds.

\begin{table}[t]
\caption{Four A100s after the 400-session burst. Each column gives the median across three seeds of the share completing by a deadline or of the p95 bounds. Times include admission and tool waits.}\label{tab:fleet_deadlines}
\centering\small
\setlength{\tabcolsep}{3.5pt}
\begin{tabular}{@{}lrrrl@{}}
\toprule
Routing & 300\,s & 600\,s & 1,200\,s & p95 (s)\\
\midrule
Escape & \num{FLTD-E4-300} & \num{FLTD-E4-600} & \num{FLTD-E4-1200} & \num{FLTD-E4-P95}\\
Capped escape & \num{FLTD-EC4-300} & \num{FLTD-EC4-600} & \num{FLTD-EC4-1200} & \num{FLTD-EC4-P95}\\
Sticky & \num{FLTD-S4-300} & \num{FLTD-S4-600} & \num{FLTD-S4-1200} & \num{FLTD-S4-P95}\\
\bottomrule
\end{tabular}
\end{table}

\paragraph{Which policy to choose?}
Sticky routing completed more sessions within 300 and 600\,s on every seed. Capped escape had a lower p95 (Table~\ref{tab:fleet_deadlines}). Least-outstanding routing attained a median of \num{FLTC-LO-TALL}\,s in its only run. A global cap of \num{FLTGCAP} before sticky routing left the targeted replica collapsed in its only run. Neither single run establishes a ranking.

The fleet theorem covers a narrower setting. A work-conserving FCFS gate assigning sessions to free slots using only past fleet events, with no migration, preserves the per-replica hit floor of Theorem~\ref{thm:capmain}(i) at $n^*$ (App.~\ref{FT:sec}).

%% file: floats/tab_capcert.tex
\begin{table}[t]
\caption{Certified caps in the calibrated model (Theorem~\ref{thm:capmain}). For each service rule we maximize the sufficient rate over caps leaving follow-up room. The gate empties repeatedly below the listed rate in units of \lref{}. The processor-sharing hit floor holds at every positive rate. Rates and shares are rounded down.}\label{tab:capcert}
\centering\small
\setlength{\tabcolsep}{3pt}
\begin{tabular}{@{}lccccc@{}}
\toprule
& \multicolumn{3}{c}{processor sharing} & \multicolumn{2}{c}{unit-rate server}\\
\cmidrule(lr){2-4}\cmidrule(l){5-6}
 & & gate empties & hits & & gate empties\\
Pool (tokens) & $n^*$ & below & at least & cap & below\\
\midrule
150,000 & \num{CSNSTAR150} & \num{CSRB150} & \num{CSHITB150} & \num{CSNA150} & \num{CSRA150}\\
300,000 & \num{CSNSTAR300} & \num{CSRB300} & \num{CSHITB300} & \num{CSNA300} & \num{CSRA300}\\
600,000 & \num{CSNSTAR600} & \num{CSRB600} & \num{CSHITB600} & \num{CSNA600} & \num{CSRA600}\\
955,757 & \num{CSNSTAR956} & \num{CSRB956} & \num{CSHITB956} & \num{CSNA956} & \num{CSRA956}\\
\bottomrule
\end{tabular}
\end{table}

%% file: floats/tab_base.tex
\begin{table}[t]
\caption{Default platform at $\num{BSTRATE}\,\lref$, means over \num{BSTNSEED} seeds. Arrivals in \num{BSTWIN} include the burst except in row 1. Rejections count against on-time completions (Box~\ref{box:terms}). Waited gives the share of admitted sessions and median wait including zeros. First-reply p95 includes gate wait.}\label{tab:base}
\centering\small
\setlength{\tabcolsep}{3pt}
\begin{tabular}{@{}lrrrr@{}}
\toprule
Control & Rejected & Waited & On time & p95 reply\\
\midrule
No burst & \num{BSTNOBURSTREF} & \num{BSTNOBURSTWAIT} (\num{BSTNOBURSTWMED}) & \num{BSTNOBURSTGOOD} & \num{BSTNOBURSTFR95}\\
\midrule
\multicolumn{5}{@{}l}{\emph{Hold sessions back: high-hit in \num{BSTPREVK} seeds}}\\
Shed at $n{=}\num{BSTCAPN}$ & \num{BSTSHEDREF} & \num{BSTSHEDWAIT} (\num{BSTSHEDWMED}) & \num{BSTSHEDGOOD} & \num{BSTSHEDFR95}\\
Shed on latency & \num{BSTSHEDLATREF} & \num{BSTSHEDLATWAIT} (\num{BSTSHEDLATWMED}) & \num{BSTSHEDLATGOOD} & \num{BSTSHEDLATFR95}\\
Parking & \num{BSTPARKREF} & \num{BSTPARKWAIT} (\num{BSTPARKWMED}) & \num{BSTPARKGOOD} & \num{BSTPARKFR95}\\
Headroom & \num{BSTHEADROOMREF} & \num{BSTHEADROOMWAIT} (\num{BSTHEADROOMWMED}) & \num{BSTHEADROOMGOOD} & \num{BSTHEADROOMFR95}\\
Session cap & \num{BSTCAPREF} & \num{BSTCAPWAIT} (\num{BSTCAPWMED}) & \num{BSTCAPGOOD} & \num{BSTCAPFR95}\\
AIMD, scaled & \num{BSTAIMDSREF} & \num{BSTAIMDSWAIT} (\num{BSTAIMDSWMED}) & \num{BSTAIMDSGOOD} & \num{BSTAIMDSFR95}\\
AIMD & \num{BSTAIMDREF} & \num{BSTAIMDWAIT} (\num{BSTAIMDWMED}) & \num{BSTAIMDGOOD} & \num{BSTAIMDFR95}\\
\midrule
\multicolumn{5}{@{}l}{\emph{Do not hold sessions back: collapsed in \num{BSTFAILK} seeds}}\\
TTL pin, soft & \num{BSTTTLSREF} & \num{BSTTTLSWAIT} (\num{BSTTTLSWMED}) & \num{BSTTTLSGOOD} & \num{BSTTTLSFR95}\\
TTL pin, hard & \num{BSTTTLHREF} & \num{BSTTTLHWAIT} (\num{BSTTTLHWMED}) & \num{BSTTTLHGOOD} & \num{BSTTTLHFR95}\\
No control & \num{BSTNONEREF} & \num{BSTNONEWAIT} (\num{BSTNONEWMED}) & \num{BSTNONEGOOD} & \num{BSTNONEFR95}\\
\bottomrule
\end{tabular}
\par\raggedright\footnotesize Shed on latency rejects while latency exceeds twice its no-burst p95. Headroom admits only while recent hits and free pool memory pass set marks. The scaled AIMD window uses workload-specific thresholds. TTL pins hold an entry for the 0.95 quantile of tool time, by the engine's session cache (soft) or a lock (hard).
\end{table}

%% file: floats/fig_trajectories.tex
\begin{figure}[t]
  \centering
  \includegraphics[width=\columnwidth]{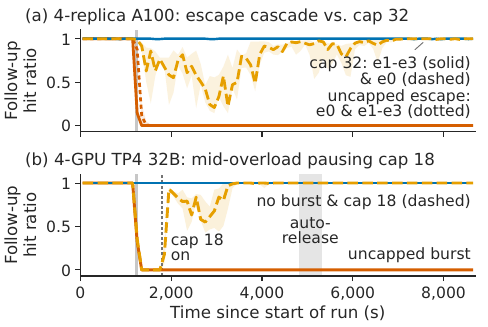}
  \caption{Follow-up hit shares by completion time (100\,s bins, median and range). Grey marks the burst. (a)~On four A100 replicas ($1.35\,\lref$ each, 400-session burst at \texttt{e0}, 3 seeds), non-migrated follow-ups lose reuse across replicas under escape routing. A cap of 32 per replica preserves reuse. (b)~On four-GPU 32B ($1.50\,\lref$, 4 seeds), a pausing cap of 18 engaged at 1,800\,s restores hits before release.}\label{fig:trajectories}
\end{figure}

%% file: sections/sec6.tex
\section{Related Work}\label{sec:related}

\paragraph{Collapse after a surge.}
\citet{lu2026cachetrap} derive a fluid model of vulnerability for disaggregated prefill and decode. They vary continuing arrivals after a surge and evaluate Basin's adaptive admission and shedding on H200s. \citet{huang2026bursts} compare matched burst and no-burst runs and derive a workload condition for draining a cold cache. We ask when the cold state becomes inevitable. In Theorem~\ref{thm:threshold}, the ordering of requests and evictions determines hits on each sample path. This yields an almost-sure result from any finite state, including a system that starts empty and receives no surge.

\paragraph{Admission and routing.}
SALT compares queueing with rejection and uses online footprint estimates~\citep{dai2026salt}. \citet{miao2026park} derive an asymptotically optimal policy for completed-turn throughput and develop PARK for routing and cache retention. Our gate bound gives sufficient conditions for the waiting queue to empty repeatedly with no rejections. We test adaptations of prefix pinning~\citep{li2025continuum} and additive-increase, multiplicative-decrease (AIMD) windows~\citep{chen2026concur} on a common engine. Related systems address session pausing~\citep{kang2026thunderagent}, fixed client populations~\citep{he2026robotfleets}, and routing for locality and load~\citep{srivatsa2025preble,xia2025skywalker} (App.~\ref{app:relatedlong}).

\paragraph{Queueing and memory.}
Our gate follows working-set control~\citep{denning1968working,denning1968thrashing,heiss1991adaptive,schroeder2006mpl,cherkasova2002session}. Eviction changes the service demand of returning turns. This couples memory-limited batching~\citep{dai2025throughput,nie2026queueing,dong2026flow,ao2026service} to the positive feedback studied in random access and metastable failures~\citep{kleinrock1975aloha,fayolle1977stability,gibbens1990bistability,bronson2021metastable,huang2022metastable}.

%% file: sections/sec7.tex
\section{Limitations}\label{sec:limits}

\paragraph{What transfers to engines?}
KV allocations can grow during decode, prefixes can match partially and schedulers can preempt requests. vLLM preempted in all \num{RTVLLOST} collapsed burst runs. Our preemption extension covers only part of Theorem~\ref{thm:threshold}. Finite runs cannot establish permanent hit loss. Near the crossover, six seeds recur across loads on A100. Evidence on A40 is coarser and the native-pool boundary remains unresolved.

\paragraph{Workload coverage.}
We use synthetic tokens or replay lengths from one coding-agent harness, without client backoff. We test host offloading on one model and GPU pool size. Our simulator and first-principles formulas miss some engine token rates by up to 42\% and mispredict preemption and gate release. We therefore treat diurnal simulations as qualitative (App.~\ref{app:regime}).

\paragraph{Choosing a cap.}
At 300k tokens the model certifies gate return for the empirical cap \num{CAPSTD} only below $\num{CNNOFIT20}\,\lref$. Conversely, at $n^*=\num{CSNSTAR300}$ and $\num{CRSRATE}\,\lref$, below the model bound of $\num{CSRB300}\,\lref$, every A100 run kept high reuse but had a terminal mean backlog of 185--262 sessions (Table~\ref{appI:tab-caprule}). A tight cap can leave the GPU idle during tool waits. When the gate is busy, compare completions to arrivals over increasing intervals, including GPU idle time. Report waits, refusals and completion shares by deadline.

\section{Conclusion}\label{sec:conclusion}
For greedy FCFS with LRU in our model, cache size can change how long reuse lasts without changing the stability boundary. Limiting active sessions can raise the sustainable rate. On engines, a high hit share alone can hide a long queue outside the server.

%% file: sections/preprint_statements.tex
\section*{Use of AI Tools}

Generative AI assisted with study design, literature review, modeling and proofs, code, analysis, figures, and writing. The authors checked the work and take responsibility for the paper.

\section*{Code Availability}

The workload generator, simulator, admission policies, configurations, selected aggregate data and reproduction scripts are available at \url{https://github.com/AkshatValse/prefix-cache-thrashing}.

\section*{Acknowledgments}

Experiments reported in this paper were conducted on the Nova cluster at Iowa State University and on the Delta system at the National Center for Supercomputing Applications (NCSA) through allocation CIS262539 from the Advanced Cyberinfrastructure Coordination Ecosystem: Services \& Support (ACCESS) program, supported by National Science Foundation grants \#2138259, \#2138286, \#2138307, \#2137603, and \#2138296. This research was also partially supported by HPC@ISU equipment at Iowa State University funded in part through NSF MRI grants 1726447 and 2018594.

%% file: sections/lean/app_methodology.tex
\section{Notation, Workloads, and Experimental Methodology}\label{app:terms}\label{app:engmethods}\label{app:notation}\label{app:claimmap}

\paragraph{Guide to the evidence.}
This appendix defines the clocks, workloads and calibration. Appendix~\ref{app:moved} reports the burst and no-burst controls, including unfinished sessions (App.~\ref{app:cost}), the rate cuts by seed (Table~\ref{tab:individual_fine}), the controller comparison (App.~\ref{app:policies}) and the routing study (App.~\ref{app:fleet}).

\paragraph{Guide to the proofs.}
For Theorem~\ref{thm:threshold}, start with the miss condition in Lemma~\ref{A:ST-A2b}, its coupling in Lemma~\ref{A:UI-LemCpp} and the eventual loss argument in Proposition~\ref{A:UI-St2}. Appendix~\ref{FM:sec} treats immediate eviction at session completion. Appendix~\ref{app:life} develops the all-hit network used in the time bounds of App.~\ref{app:time}. For Theorem~\ref{thm:capmain}, see the cap analysis in Apps.~\ref{app:capproofs} and~\ref{app:lossless}. Appendix~\ref{FT:sec} treats routing and pooled admission.

\subsection{Operational glossary and mathematical notation}\label{appK:notation}
Table~\ref{tab:glossary} summarizes all operational definitions and regime thresholds used across the empirical and theoretical sections, and Table~\ref{appK:tab-model} lists shared mathematical notation for the queueing analysis. Throughout the upper-bound proofs of App.~\ref{app:model} and the cap/persistence analyses of Apps.~\ref{app:life} to~\ref{app:lossless}, service costs and rates are normalized by the upper server speed $\muhi$ (so total rate satisfies $\sigma\le1$, with $\mu=\mulo/\muhi$).
\input{sections/tab_glossary}

\begin{table}[!t]
\centering\footnotesize
\caption{Summary of shared mathematical notation across the queueing model and admission-control proofs.}\label{appK:tab-model}\label{appK:tab-rest}
\setlength{\tabcolsep}{2.5pt}
\begin{tabular}{@{}>{\raggedright\arraybackslash}p{2.35cm}>{\raggedright\arraybackslash}p{5.5cm}@{}}
\toprule
Symbol & Definition\\
\midrule
$\lambda$ & Exogenous Poisson session arrival rate (sessions/s)\\
$T, K, G_k$ & Session turn count, upper bound $K$, survival $G_k=P(T\ge k)$\\
$Z, \bar z, D$ & Inter-turn tool think time, per-gap mean $\bar z$, total mean $E[T-1]\bar z$\\
$c^m_k, c^h_k$ & Service work of turn $k$ on miss and hit ($0<c^h_k\le c^m_k$, $c^h_1=c^m_1$)\\
$W_m, W_h, \Wmax$ & Mean all-miss work $\sum_k G_k c^m_k$, mean all-hit work, max $\sum_{k\le K}c^m_k$\\
$\lmiss, \lref$ & Theoretical capacity $1/W_m$; empirical 32-session cache-off rate\\
$\rhoK, \rhoh$ & All-miss traffic intensity $\lambda/\lmiss$; all-hit load $\lambda W_h$\\
$\poolM, \Emax$ & KV pool size (tokens); maximum per-turn reservation ($\Emax\le\poolM$)\\
$e_{j,k}, x_{j,k}$ & Reservation and cached context size of session $j$ after turn $k$\\
$\outreq(t)$ & Total outstanding requests (waiting plus running) at time $t$\\
$\sigma, \sigmam$ & Instantaneous total service rate (hit-valued vs.\ miss-valued; $\sigmam\ge\sigma$)\\
$\muone, \mulo, \muhi, \mustar$ & Busy miss-rate floor $\muone$, rate bounds $[\mulo,\muhi]$, deep-queue rate $\mustar$\\
$n, n^*, \beta_n, \bar m_n$ & Session cap, optimal certified cap, window constant~\eqref{appC1:beta}, miss-work bound\\
$\lambda_B(n)$ & Processor-sharing queue-stability rate $(W_h+\bar m_n+D/(n\beta_n))^{-1}$\\
\bottomrule
\end{tabular}
\end{table}

\subsection{Workload specifications}\label{appK:workload}\label{appK:sp}
Table~\ref{appK:tab-workload} summarizes our synthetic, trace-fitted, and shared-prefix workload distributions. In the default synthetic workload, turn counts follow $T=\min(G,60)$ with $G\sim\mathrm{Geom}(1/15)$ ($E[T]=14.76$), turn~1 submits 2,000 token IDs sampled uniformly from $[1{,}000, 100{,}000)$, greedy decoding generates exactly 100 tokens per turn, and each follow-up appends the prior 100-token decode plus 550 fresh uniform IDs (turn $k$ submits $2{,}000+650(k-1)$ tokens, reaching 40,350 tokens at turn~60), separated by exponential tool think times of mean 5\,s.

\begin{table}[!t]
\centering\scriptsize
\caption{Parameterized workload families evaluated alongside the SWE-bench Verified trajectory replay.}\label{appK:tab-workload}
\setlength{\tabcolsep}{2.5pt}
\begin{tabular}{@{}>{\raggedright\arraybackslash}p{1.55cm}>{\raggedright\arraybackslash}p{2.05cm}>{\raggedright\arraybackslash}p{2.05cm}>{\raggedright\arraybackslash}p{2.05cm}@{}}
\toprule
Parameter & Synthetic default & Trace-fitted & Shared prefix\\
\midrule
Initial prompt & 2,000 tokens & 1,862 tokens & 8,000 shared + 2,000\\
Added / turn & 550 fresh + decode & 429 fresh + decode & 550 fresh + decode\\
Decode length & 100, fixed & 269, fixed & lognormal (mean 100, CV 1.0, $[16,512]$)\\
Turn count $T$ & $\min(\text{Geom},60)$, $E[T]=14.76$ & $\min(\text{Geom},60)$, $E[T]=34.79$ & as synthetic default\\
Tool time & $\mathrm{Exp}$ (mean 5\,s) & lognormal (mean 1.39\,s, CV 5.8) & as synthetic default\\
Burst size & 200 sessions & 100 sessions & 200 sessions\\
\bottomrule
\end{tabular}
\end{table}

The \emph{trace-fitted} configuration fits parametric turn-count and tool-time distributions to mini-SWE-agent trajectories on SWE-bench Verified~\citep{sweagent2026miniswe,openai2024swebenchverified} using synthetic random token IDs on an A100 SXM4 80GB ($\lref=0.01611$ sessions/s). By contrast, our \emph{coding-agent replay} directly replays session-by-session turn counts, prompt lengths, decode lengths, and tool durations drawn from \num{TRTSESS} recorded SWE-bench Verified sessions (truncating the longest \num{TRTSHORT} trajectories at the 49,152-token context or 60-turn limit, affecting \num{TRTTURNPCT} of turns and \num{TRTTOKPCT} of prompt tokens; $\lref=\num{TRTLREF}$ sessions/s). Finally, the \emph{shared-prefix} workload prepends a common 8,000-token prefix block drawn once per run to every session, samples per-turn decode lengths from a clipped lognormal law on $[16,512]$ (raised 57,344-token context limit), and scores follow-up hits on the private prompt suffix ($(\text{cached}-8{,}000)>0.5(\text{prompt}-8{,}000)$).

\subsection{Engines, hardware platforms, and calibrations}\label{app:a40cal}
All experiments run SGLang 0.5.22~\citep{zheng2024sglang} or vLLM 0.32.0~\citep{kwon2023vllm} under FCFS admission (except the dedicated longest-prefix-match study in App.~\ref{app:collapse}) with shipped LRU prefix-cache eviction; SGLang runs with its default waiting-prefix refresh flag (\texttt{SGLANG\_ENABLE\_WAITING\_PREFIX\_REFRESH=1}). Across \num{PRQ313RUNS} logged FCFS SGLang single-GPU trajectories, 260 served Qwen2.5-7B-Instruct~\citep{qwen2024qwen25}, 33 Llama-3.1-8B-Instruct~\citep{grattafiori2024llama3}, and \num{PRQ313OTHER} DeepSeek-V2-Lite-Chat or Qwen3.5-9B across A100 80GB PCIe, A100 80GB SXM4, and H200 141GB NVL GPUs, complemented by our single-GPU 48\,GB A40 suite, four-GPU tensor-parallel Qwen2.5-32B-Instruct suite ($4\times$A100 40GB, pool \num{CELLBPOOL} tokens), and four-replica routed A100 fleet ($4\times$A100, \num{FLTPOOL} tokens per replica).

\paragraph{Closed-loop \lref{} and A40 calibrations.} Each hardware-model-workload cell is calibrated independently with prefix caching disabled by running a 32-session closed loop (immediately replacing each completed session) and dividing turn throughput by mean session turns ($\lref=0.07153$ sessions/s on the default A100 setup). Every experiment begins on a freshly flushed server verified with a canary probe; paired arms share common-random-number session plans per seed. Paired burst and coarse-cut runs execute for 8,700\,s (deep cuts to $0.15$ to $0.30\,\lref$: 10,800\,s; burst-free lifetime runs: 28,800\,s; long/fine rate cuts: 39,600 to 43,200\,s).

On the 48\,GB A40 platform (Table~\ref{tab:a40cal}), each cell was calibrated separately over 2,700\,s following a 900\,s warm-up (10,800\,s after 2,700\,s warm-up on the replay). Deep-queue flatness checks ($|d|\le\num{SATSLIM}$ with 95\% CI inside $\pm\num{SATSBAND}$) between 256 and 512 closed-loop sessions remained unresolved at 300,000 tokens ($d={}$\num{DCALC1D}, [\num{DCALC1DLO}, \num{DCALC1DHI}]; 512-session throughput \num{DCALC1XSTAR} [\num{DCALC1XLO}, \num{DCALC1XHI}]\,\lref{} over \num{DCALC1XK} runs) and unresolved at 200,000 tokens ($d=\num{DCALC3D}$, [\num{DCALC3DLO}, \num{DCALC3DHI}]; 512-session throughput \num{DCALC3XSTAR} [\num{DCALC3XLO}, \num{DCALC3XHI}]\,\lref{} over \num{DCALC3XK} runs); accordingly, A40 rate cuts are parameterized directly in multiples of the A40's \lref{}. With caching enabled on the A40 at 300,000 tokens, closed-loop throughput peaked at \num{DCALC2MUMAX} sessions/s at concurrency \num{DCALC2NCAP} (512-session cache-on rate \num{DCALC2XON}\,\lref{}), whereas Theorem~\ref{thm:capmain}'s pool-sized rule gives $n^*=\num{DCALC2NSTAR}$. All A40, four-GPU 32B, and four-replica fleet counts are reported separately and never pooled into A100/H200 single-GPU totals.

\begin{table}[!t]
\caption{Single-GPU 48\,GB A40 closed-loop calibrations (Qwen2.5-7B-Instruct, SGLang 0.5.22). \lref{} reports cache-off sessions/s ($N$ runs); ``At 512'' reports 512-session throughput in multiples of \lref.}\label{tab:a40cal}
\centering\scriptsize\setlength{\tabcolsep}{2.2pt}
\begin{tabular}{@{}lllll@{}}
\toprule
Configuration & \lref{} (runs) & Tok/s & Flatness check & At 512 ($\times\lref$)\\
\midrule
300k pool, synthetic & \num{DCALC1LREF} (\num{DCALC1LREFN}) & \num{DCALC1TOK} & unresolved & \num{DCALC1XSTAR}\\
200k pool, synthetic & \num{DCALC3LREF} (\num{DCALC3LREFN}) & \num{DCALC3TOK} & unresolved & \num{DCALC3XSTAR}\\
300k pool, replay & \num{DCALC4LREF} (\num{DCALC4LREFN}) & \num{DCALC4TOK} & -- & --\\
\bottomrule
\end{tabular}
\end{table}

\subsection{Telemetry and model-engine hypothesis alignment}
Client request logs record $\outreq(t)$ directly as requests sent and not yet completed (encompassing queued and running requests). Follow-ups are turns $k\ge2$ completing after turn $k-1$ with reported cached-token telemetry, and $\poolM$ is read from the engine's startup pool capacity (one TP rank's KV token capacity under tensor parallelism; block count times block size on vLLM). Table~\ref{tab:hyp} details how each formal hypothesis of Theorem~\ref{thm:threshold} compares against SGLang and vLLM source code, isolated single-request eviction probes, and server preemption/retraction logs.
\input{sections/tab_hyp}

%% file: sections/tab_glossary.tex
\begin{table*}[!t]
\caption{Glossary of operational terms and mathematical symbols. ``Empirical'' denotes quantities measured on serving engines; ``Model'' denotes quantities in the queueing system of Sec.~\ref{sec:model}; ``Design'' denotes experimental parameters.}\label{tab:glossary}\label{tab:quantities}\label{tab:terms}
\centering\footnotesize
\setlength{\tabcolsep}{4pt}\renewcommand{\arraystretch}{1.05}
\begin{tabular}{@{}>{\raggedright\arraybackslash}p{3.1cm} >{\raggedright\arraybackslash}p{11.3cm} >{\raggedright\arraybackslash}p{2.0cm}@{}}
\toprule
Term or symbol & Definition & Scope\\
\midrule
\textit{session}, turn & Multi-turn interaction sequence of an LLM agent; each request-response round is a turn. & design\\
\textit{follow-up} & Any turn $k\ge2$ of a session. & design\\
\textit{active session} & A session between its first submitted request and the completion of its final turn. & empirical\\
\textit{hit} & Empirically, a follow-up with $>50\%$ of prompt tokens served from prefix cache; in the model, a follow-up whose session entry remains cached at admission. & empirical; model\\
\textit{default configuration} & Qwen2.5-7B-Instruct on SGLang 0.5.22 over one A100 80\,GB PCIe GPU with a 300,000-token KV pool. & design\\
$\lambda$ & Exogenous Poisson session arrival rate (sessions/s). & design; model\\
\poolM & Prefix-cache memory pool capacity in tokens (``native pool'' denotes the engine's unpinned default allocation). & design; model\\
\textit{cache-off rate} (all-miss rate), \lref & Turn throughput with caching off at 32 closed-loop sessions divided by mean turns per session ($0.07153$ sessions/s on the default configuration); unit for normalized arrival rates. & empirical\\
\textit{cache-sustained load} & Throughput region above \lref{} sustainable only while follow-up turns achieve cache hits. & empirical; model\\
\lmiss & Theoretical unit-speed all-miss capacity $(\sum_{k\ge1}G_k c^m_k)^{-1}$, calibrated to equal \lref. & model\\
\textit{saturated rate}, \mustar & Total service speed of the model server while busy (Theorem~\ref{thm:threshold}). & model\\
$\hat\mu_*$ ($x_*$) & Deep-queue throughput with negligible hits in multiples of \lref{} (Sec.~\ref{sec:mapping}). & empirical\\
$\lambda_c=\mustar\lmiss$ & Exact stability threshold of Theorem~\ref{thm:threshold}. & model\\
$\outreq(t)$ & Total outstanding requests at time $t$ (waiting in queue plus actively running). & empirical; model\\
\textit{burst} & Injection of extra sessions within a 60\,s window starting at $1{,}200$\,s (200 sessions by default; \num{TRTBURSTN} on replay; \num{DOSELEVLO} to \num{DOSELEVHI} in dose-response tests; 10 or 30\,min in spread tests). & design\\
\textit{high-hit regime} (hit state) & High-efficiency regime: $>80\%$ all-turn hit share and $<20$ mean outstanding requests plus gated sessions over the final 300\,s. & empirical\\
\textit{collapsed regime} (trap) & Fewer than 20\% of follow-ups hit over the final 3,000\,s. Backlog growth is a separate outcome (App.~\ref{app:limits}). In the model, hits eventually cease. & empirical, model\\
\textit{recovered} (returned) & Trajectory entering the trap that terminates in the hit state. & empirical\\
\textit{classed below / above} & A fine cut is \emph{below} if hits return or backlog slope is below $-\delta$, \emph{above} if hits stay low and slope exceeds $\delta$, and \emph{undecided} otherwise. In sessions/s, $\delta=0.0005$ on A100 and approximately $0.00025944$ and $0.00026326$ on A40 at 300k and 200k tokens, respectively. & empirical\\
\textit{session cap}, $n$ & Client-side lossless gate holding new arrivals whenever $n$ sessions are active; in mid-trap rescue, active sessions also pause between turns while concurrency exceeds $n$ and the gate auto-releases after queues stay empty for 300\,s. & design\\
\textit{rate cut} & Step reduction of the arrival rate to a target multiple of \lref{} at $2{,}400$\,s ($1{,}200$\,s after burst start). & design\\
\textit{on-time goodput} & Sessions of a fixed arrival window whose time from arrival to finish, less tool time, is at most twice the no-burst p95 of that time. & empirical\\
\textit{replication} (seed) & Shared random seed fixing arrival timestamps, turn counts, and tool think times across paired arms. & design\\
$\tau_1$ & First eviction of a still-needed session context or blocked follow-up send in the finite-horizon persistence analysis. & model\\
\bottomrule
\end{tabular}
\end{table*}

%% file: sections/tab_hyp.tex
\begin{table*}[!t]
\centering\fontsize{8}{9}\selectfont
\setlength{\tabcolsep}{3pt}\renewcommand{\arraystretch}{0.92}
\caption{Comparison between the hypotheses of Theorem~\ref{thm:threshold} (full form in App.~\ref{A:sec-arch}) and production serving engines (SGLang 0.5.22 and vLLM 0.32.0). Codes: D = enforced by benchmark design; S = verified in engine source code; P = verified via isolated single-request eviction probes; M = empirically measured under load; N = not directly measured under load.}\label{tab:hyp}
\begin{tabular}{@{}>{\raggedright\arraybackslash}p{1.9cm}>{\raggedright\arraybackslash}p{5.1cm}>{\raggedright\arraybackslash}p{2.0cm}>{\raggedright\arraybackslash}p{7.45cm}@{}}
\toprule
Hypothesis & Mathematical statement & Engine requirement & Empirical and source-level alignment\\
\midrule
(K$_{\rm fm}$): workload & Poisson arrivals plus finite bursts; i.i.d.\ bounded turn counts and finite-mean tool times; non-decreasing contexts fitting $\poolM$ & Matching session traffic & D: holds by construction on synthetic benchmarks (Sec.~\ref{sec:setting}); SWE-bench replays use recorded trajectory lengths/timings rather than i.i.d.\ draws (App.~\ref{app:limits})\\
(K$_{\rm fm}$): cache & One entry per session; FCFS admission without overtaking; whole-context LRU eviction on demand; no waiting refresh & Whole-context FCFS + LRU & S/P: both engines use FCFS without overtaking and evict least-recently-used contexts in isolated probes, but share blocks/pages by content, evict from context tails at decode allocations, and (on SGLang) refresh waiting prefixes\\
(K$_{\rm fm}$): hit rule & Follow-up hits iff its entire session entry remains cached at admission & All-or-nothing prefix reuse & S/P/M: engines reuse longest cached prefixes at page/16-token-block granularity (App.~\ref{PP:sec} proves partial tail eviction preserves $\lambda_c=\mustar\lmiss$); empirical hits use a $>50\%$ cached-prompt threshold\\
(C): work costs & Turn $k$ requires fixed work $0<c^h_k\le c^m_k$; turn 1 misses & Deterministic per-turn work & N: real GPU batch efficiency varies with batch composition; persistence estimates fit effective cost constants (App.~\ref{appC1:proxy})\\
(R), (Hi), (I) & Non-anticipating service rates bounded above by $\mu_{\rm hi}$, immediate head admission when idle & Non-clairvoyant bounded scheduler & N: standard systems properties not separately instrumented at per-step resolution\\
(Sat$^m$-1) & Running requests receive miss-valued rate bounded away from zero (no mid-turn stall) & No request retraction/preemption & S/M: both engines can preempt under KV shortage (SGLang retracts to queue tail; vLLM preempts to queue head). Server logs show zero retractions across \num{PRESGL0} SGLang runs versus \num{PREVLLMRNG} preemptions in each of \num{PREVLLMN} uncapped bursted vLLM runs (modeled in App.~\ref{PE:sec})\\
(S$_*$) & At large backlog, miss-valued service rate converges to \mustar & Stationary deep-queue throughput & M: stationary in the mean between \num{SATNLO} and \num{SATNHI} closed-loop sessions at 300,000 tokens (flatness band met with cache on and cache off), though non-flat across \num{SATWLEN} windows; at the native pool, cache off met the flatness band while cache on remained unresolved (App.~\ref{app:cuts})\\
Keep mode & Completed sessions' final contexts remain cached until evicted & Post-session cache retention & S/P: matches both engines (prompts and outputs remain cached and evictable without session-end purge, up to trailing partial block/page)\\
\midrule
$\mustar \leftrightarrow \hat\mu_*$ & Deep-queue saturation multiplier & Empirical identification & M: $\hat\mu_*=\num{SATXSTAR}$ \num{SATXSTARCI} at 300,000 tokens on A100 (native pool deepest-level rate \num{SATNSTAR} \num{SATNSTARCI}; A40 calibrations in Table~\ref{tab:a40cal})\\
$\lmiss \leftrightarrow \lref$ & Unit-speed all-miss session capacity & 32-session cache-off calibration & D/M: \lmiss{} is calibrated to closed-loop \lref{} at 32 sessions (Sec.~\ref{sec:mapping})\\
\textsc{Model}, \textsc{Greedy}, \textsc{Speed} & Main-text specialization of Theorem~\ref{thm:threshold} (Corollary~\ref{A:TH1-CorS}) & Combined specialization & Specializes general hypotheses (K$_{\rm fm}$), (C), (R), (Hi), (I), (Sat$^m$-1), and (S$_*$) at constant busy speed \mustar\\
\bottomrule
\end{tabular}
\end{table*}

%% file: sections/lean/app_empirical.tex
\section{Extended Empirical Results, Ablations, and Scope}\label{app:moved}\label{app:registrations}\label{app:status}

\subsection{Single-engine collapse, gradual bursts, dose-response, and scheduler variants}\label{app:collapse}\label{app:seeds}\label{app:spreadnova}\label{app:t1spread}\label{app:dose}\label{app:lpmrec}\label{sec:lpm}\label{app:cellb}\label{app:furthertests}

\paragraph{Fresh-seed replications and auxiliary perturbation checks.} Beyond the initial five-configuration burst suite (\num{CLBURSTTRAP} bursted runs trapped, \num{CLNOBURSTHIT} unbursted and \num{CLCAPHIT} capped runs in the hit state; paired sign-test $p=\num{PAIRE2SEED}$ across 3 shared seeds), we evaluated 10 fresh seed replications (\num{SEEDSLIST}, planned load within \num{SEEDSBAND}\,$\lref$, skipping seed \num{SEEDSSKIP} at $\num{SEEDSSKIPLOAD}\,\lref$) on the default A100 setup at $\num{SEEDSRATE}\,\lref$ (\num{SEEDSVALID} valid runs). Every unbursted trajectory remained in the hit state (\num{SEEDSNOBURSTGOOD}), every uncapped burst trajectory collapsed into the trap (\num{SEEDSBURSTTRAP}; paired sign-test $p=\num{SEEDSPP}$, with positive backlog slopes in all ten and slopes exceeding half the excess arrival rate over \lref{} in \num{SEEDSCALLED}), and activating the 20-session pausing rescue cap at 1,800\,s restored the hit state in every replication (\num{SEEDSRESCUEGOOD}; $p=\num{SEEDSCP}$). In auxiliary single-engine perturbation experiments on the default setup, temporarily halting new arrivals for 600\,s left trapped engines collapsed in 2 of 2 runs whereas a 3,600\,s halt drained the backlog in 2 of 2 runs; similarly, injecting a 15-minute $+30$\,s tool-latency slowdown without an arrival burst induced collapse in 1 of 3 runs (0 of 3 at $+10$\,s).

\paragraph{Gradual 10- and 30-minute traffic bursts on A100 and 48\,GB A40.} To test whether cache collapse requires an impulsive one-minute spike, we injected the same 200 extra sessions uniformly over 1, 10, or 30 minutes starting at 1,200\,s on both the default A100 80GB setup ($\num{SNOVARATE}\,\lref$, 8 fresh seeds \num{SNOVASEEDS} in load band \num{SNOVABAND}\,$\lref$, realized loads \num{SNOVALOADS}\,$\lref$, design burst intensities \num{SNOVADESB1}, \num{SNOVADESB10}, and \num{SNOVADESB30}\,\lref{}; \num{SNOVAVALID} valid runs) and a 48\,GB A40 ($\num{T1A40RATE}\,\lref$, 8 fresh seeds \num{T1A40SEEDS}, plus a 4-seed baseline check at $\num{T1A40HRATE}\,\lref$ on seeds \num{T1A40HSEEDS}; \num{T1A40NVALID} of \num{T1A40NRUN} valid runs). Evaluation windows remained fixed in wall-clock run time ($[5{,}700, 8{,}700)$\,s for trap classification, final 300\,s for hit state). Table~\ref{appI:tab-t1spread} summarizes both platforms: unbursted runs sustained the hit state across all seeds (\num{SNOVANB} on A100; \num{T1A40NB} at $1.65\,\lref$ and \num{T1A40HNB} at $1.35\,\lref$ on A40), whereas 200 extra sessions collapsed every run whether concentrated in 1 minute (\num{SNOVAB1}; \num{T1A40B1}) or spread over 10 minutes (\num{SNOVAB10}; \num{T1A40B10}) or 30 minutes (\num{SNOVAB30}; \num{T1A40B30}; exact one-sided sign-test $p=\num{SNOVAP}$, 95\% Clopper-Pearson lower bound \num{SNOVACPLO} per 8-seed arm; positive queue-growth slope held in \num{T1A40CALLB1}, \num{T1A40CALLB10}, and \num{T1A40CALLB30} A40 runs).

\begin{table}[t]
\caption{Gradual versus concentrated 200-session bursts on A100 80GB and 48\,GB A40 (Qwen2.5-7B-Instruct, SGLang 0.5.22, 300,000-token pool; platforms calibrated and reported separately). Entries report $k$ of $N$ seeds reaching the indicated terminal regime.}\label{appI:tab-t1spread}
\centering\scriptsize\setlength{\tabcolsep}{2.0pt}
\begin{tabular}{@{}>{\raggedright\arraybackslash}p{3.65cm}p{0.85cm}p{1.15cm}p{2.05cm}@{}}
\toprule
Platform and arm & Rate & Outcome & Sign $p$ (95\% LB)\\
\midrule
A100: no burst (hit state) & \num{SNOVARATE} & \num{SNOVANB} & \num{SNOVAP} (\num{SNOVACPLO})\\
A100: 200 sessions in 60\,s (trapped) & \num{SNOVARATE} & \num{SNOVAB1} & \num{SNOVAP} (\num{SNOVACPLO})\\
A100: 200 sessions over 600\,s (trapped) & \num{SNOVARATE} & \num{SNOVAB10} & \num{SNOVAP} (\num{SNOVACPLO})\\
A100: 200 sessions over 1,800\,s (trapped) & \num{SNOVARATE} & \num{SNOVAB30} & \num{SNOVAP} (\num{SNOVACPLO})\\
\midrule
A40: no burst (hit state) & \num{T1A40RATE} & \num{T1A40NB} & \num{T1A40NBP} (\num{T1A40NBCP})\\
A40: 200 sessions in \num{T1A40W1} (trapped) & \num{T1A40RATE} & \num{T1A40B1} & \num{T1A40B1P} (\num{T1A40B1CP})\\
A40: 200 sessions over \num{T1A40W10} (trapped) & \num{T1A40RATE} & \num{T1A40B10} & \num{T1A40B10P} (\num{T1A40B10CP})\\
A40: 200 sessions over \num{T1A40W30} (trapped) & \num{T1A40RATE} & \num{T1A40B30} & \num{T1A40B30P} (\num{T1A40B30CP})\\
A40: no burst (hit state) & \num{T1A40HRATE} & \num{T1A40HNB} & \num{T1A40HNBP} (\num{T1A40HNBCP})\\
A40: 200 sessions in \num{T1A40W1} (trapped) & \num{T1A40HRATE} & \num{T1A40HB1} & \num{T1A40HB1P} (\num{T1A40HB1CP})\\
\bottomrule
\end{tabular}
\end{table}

\paragraph{Burst-size dose-response and shared-prefix workload.} Sweeping one-minute burst sizes across \num{DOSELEVELSOR} sessions at $\num{DOSERATE}\,\lref$ on \num{DOSENSEED} fresh seeds (\num{DOSESEEDS}, \num{DOSENRUN} runs of \num{DOSELEN}) produced a sharp monotone transition within every informative seed (\num{DOSEMONO}; exact within-seed permutation test $T=\num{DOSEB1T}$, $p=\num{DOSEB1P}$):
\begin{center}\scriptsize\setlength{\tabcolsep}{3pt}
\begin{tabular}{@{}lccccc@{}}
\toprule
Burst size (60\,s) & 25 & 40 & 50 & 60 & 100\\
\midrule
Engine trapped & \num{DOSEK25} & \num{DOSEK40} & \num{DOSEK50} & \num{DOSEK60} & \num{DOSEK100}\\
Simulator (\num{DOSESIMN}/lvl) & \num{DOSESIMK25} & \num{DOSESIMK40} & \num{DOSESIMK50} & \num{DOSESIMK60} & \num{DOSESIMK100}\\
\bottomrule
\end{tabular}
\end{center}
The empirical 50\% transition sits between \num{DOSEBRLO} and \num{DOSEBRHI} sessions, slightly below the discrete-event simulator's pre-computed critical burst of \num{DOSESIMB50} sessions (by one ladder step). Under the 8,000-token shared-prefix workload at $\num{SPRSTAR}\,\lref$ (App.~\ref{appK:workload}), the shared system prompt remained cached throughout, yet private conversation suffixes still collapsed in \num{SPPRIM} bursted seeds while surviving in \num{SPPRIM} unbursted and \num{SPPRIM} capped seeds; cutting load to \num{SPCUTLVL} times the estimated trapped private-suffix rate produced negative queue drift in 2 of 3 seeds without restoring hits before run end (consistent with Proposition~\ref{PP:sp}'s effective-pool reduction within calibration uncertainty).

\paragraph{Four-GPU 32B tensor-parallel evaluation.} On Qwen2.5-32B-Instruct served with tensor parallelism 4 across four A100 40GB GPUs (SGLang 0.5.22, pool \num{CELLBPOOL} tokens per rank, \num{CELLBNRUNS} runs of \num{CELLBLEN} across seeds \num{CELLBSEEDS} at $\num{CELLBRATEONE}$ and $\num{CELLBRATETWO}\,\lref$), unbursted baselines remained in the hit state in \num{CELLBNBONE} and \num{CELLBNBTWO} runs, and from-start cap $n=\num{CELLBNCAP}$ preserved the hit state in \num{CELLBCRONE} and \num{CELLBCRTWO} runs. Relative to predictions, the measured hit-loss onset (\num{CELLBPREDONSETMEAS} sessions) fell 5.66\% below the primary simulator forecast (28.96) and 8.04\% below the analytical forecast (29.71). The peak throughput ratio of $\num{CELLBPREDPEAKMEAS}$ fell 9.22\% below the primary forecast of 3.081. Secondary estimates based on the fluid crossing and smoothed simulator curve gave onset errors of 4.54\% and 5.60\%, respectively. The smoothed peak estimate differed by 7.03\%. The measured cap was \num{CELLBNCAP} compared with 20 predicted. The warm edge from empty was $\num{CELLBMSTAR}\,\lref$. For a 60\,s burst at $\num{CELLBRATEONE}\,\lref$, 60 extra sessions stayed healthy and 100 triggered collapse. The simulator assigned this bracket probability 0.39. Table~\ref{appI:tab-cellb} details all \num{CELLBBURSTN} uncapped 200-session burst runs over the evaluation window $[5{,}700, 8{,}700)$\,s: every burst run suffered complete hit collapse (0.0 follow-up hit share, uncached prefill within \num{CELLBTOKTOL} of \lref{}), and every backlog slope was positive. Of these, \num{CELLBBTONE} runs at $\num{CELLBRATEONE}\,\lref$ and \num{CELLBBTTWO} at $\num{CELLBRATETWO}\,\lref$ (\num{CELLBTRAPN} of \num{CELLBBURSTN} total) also exceeded the stricter backlog-growth threshold of half the excess arrival rate over \lref{} (mid-collapse pausing-cap recovery on four separate 32B seeds is evaluated in App.~\ref{app:policies}).

\begin{table}[t]
\caption{Uncapped 32B bursts on four A100s over the final \num{CELLBWIN}. All runs lost hits. The final column indicates whether the backlog slope (sessions/s) also exceeded half the excess arrival rate over \lref{}.}\label{appI:tab-cellb}
\centering\scriptsize\setlength{\tabcolsep}{2.2pt}
\begin{tabular}{@{}ccrrrl@{}}
\toprule
Rate & Seed & Hit share & Slope & Threshold & Above threshold\\
\midrule
\num{CELLBRATEONE} & \num{CELLBRUNONE0SEED} & \num{CELLBRUNONE0HIT} & \num{CELLBRUNONE0SLOPE} & \num{CELLBTHRONE} & No\\
\num{CELLBRATEONE} & \num{CELLBRUNONE1SEED} & \num{CELLBRUNONE1HIT} & \num{CELLBRUNONE1SLOPE} & \num{CELLBTHRONE} & No\\
\num{CELLBRATEONE} & \num{CELLBRUNONE2SEED} & \num{CELLBRUNONE2HIT} & \num{CELLBRUNONE2SLOPE} & \num{CELLBTHRONE} & Yes\\
\num{CELLBRATEONE} & \num{CELLBRUNONE3SEED} & \num{CELLBRUNONE3HIT} & \num{CELLBRUNONE3SLOPE} & \num{CELLBTHRONE} & Yes\\
\num{CELLBRATETWO} & \num{CELLBRUNTWO0SEED} & \num{CELLBRUNTWO0HIT} & \num{CELLBRUNTWO0SLOPE} & \num{CELLBTHRTWO} & Yes\\
\num{CELLBRATETWO} & \num{CELLBRUNTWO1SEED} & \num{CELLBRUNTWO1HIT} & \num{CELLBRUNTWO1SLOPE} & \num{CELLBTHRTWO} & No\\
\num{CELLBRATETWO} & \num{CELLBRUNTWO2SEED} & \num{CELLBRUNTWO2HIT} & \num{CELLBRUNTWO2SLOPE} & \num{CELLBTHRTWO} & Yes\\
\num{CELLBRATETWO} & \num{CELLBRUNTWO3SEED} & \num{CELLBRUNTWO3HIT} & \num{CELLBRUNTWO3SLOPE} & \num{CELLBTHRTWO} & Yes\\
\bottomrule
\end{tabular}
\end{table}

\paragraph{Longest-prefix-match scheduling.} SGLang 0.5.22 optionally schedules waiting requests by longest cached prefix match (LPM), reverting to FCFS whenever more than \num{LPMTTHRESH} requests wait. Across the 10 fresh-seed plans at $\num{SEEDSRATE}\,\lref$, unbursted LPM runs stayed in the hit state in \num{LPMTLNK} seeds, whereas bursted LPM runs collapsed into the trap in \num{LPMTLSK} seeds (95\% CI \num{LPMTLSCI}; one seed ended intermediate and one in the hit state), and in every trapped trajectory the waiting queue crossed the \num{LPMTTHRESH}-request FCFS fallback threshold prior to hit loss (\num{LPMTLXFIRST}). Removing the FCFS fallback via an engine hook eliminated strict trap outcomes (\num{LPMTLIK} trapped, paired difference $p=\num{LPMTLIP}$ across \num{LPMTLIB} untied pairs; queue length still exceeded \num{LPMTTHRESH} in \num{LPMTLIQ} runs), but left \num{LPMTLINEITHER} runs in an intermediate degraded state (\num{LPMTLIREC} returning to the hit state) due to starvation of cold first turns behind cached follow-ups.

\paragraph{Burst-free multi-hour persistence and pool scaling.} Starting from an empty cache without any external burst over 8-hour (28,800\,s) horizons (Fig.~\ref{fig:life}), trajectories on the default 300,000-token setup sustained hits in all runs at $2.0\,\lref$ (\num{CLLIFE20} losing hits) but collapsed spontaneously in \num{CLLIFE25} runs at $2.5\,\lref$, whereas doubling the pool to 600,000 tokens showed no collapse within the observation window at $2.5\,\lref$ (\num{CLLIFE600} losing hits). Sweeping seven pool capacities from \num{POOLMLO} to \num{POOLMHI} tokens at $\num{POOLRATE}\,\lref$ (\num{POOLNSEED} matched replications per pool) showed a positive trend in survival time censored at 8\,h (matched rank statistic $S=89$, exact one-sided $p\le\num{POOLP7}$). Seed 101 lost reuse at 15,700\,s with 325k tokens and at 15,600\,s with 350k. In a separate earlier subset of \num{EXPNBN} unbursted, uncapped runs above \lref{} lasting 3,000 or 8,700\,s, excluding the 8\,h sweeps, \num{EXPNBLOST} lost hits before termination (\num{EXPNBEDGELOST} high-rate orientation runs above tested baseline rates and \num{EXPNBRECLOST} of \num{EXPNBTOOLN} runs with artificially slowed tool times), while zero of \num{EXPNBARMN} matched no-burst control arms lost hits.

\subsection{Per-session latency, uncached compute, and throughput cost of collapse}\label{app:cost}\label{appH:cost}
To quantify the user-facing and GPU-efficiency cost of operating inside a cache trap, Table~\ref{appH:tab-cost} evaluates identical Poisson-stream sessions arriving \num{SC-AFTLO} to \num{SC-AFTHI}\,s after burst onset ($[\num{SC-WLO},\num{SC-WHI})$\,s of each \num{SC-RUNLEN}\,s run with burst at \num{SC-TBURST}\,s) across \num{SC-NROWS} configuration-rate pairs (\num{SC-NSEED} seeds per synthetic cell, \num{SC-NSEEDTRC} on trace-fitted; \num{SC-NRUNS} runs total) plus the three initial mid-trap rescue cells. \emph{Session time} measures end-to-end wall time from arrival to final-turn completion, including any client gate wait; sessions still incomplete at \num{SC-RUNLEN}\,s are tallied under \emph{Unfinished (\%)} and treated via exact right-censoring bounds. \emph{Uncached tokens per request} averages uncached prompt tokens across successful requests sent in $[\num{SC-WLO},\num{SC-RUNLEN})$\,s, and \emph{Sessions per GPU-h} counts total completed sessions per GPU-hour over the same interval. (Across the wider window \num{BSTWIN} that includes burst arrivals themselves, median run-level p95 first-reply time was \num{OPFRP95NOBURST} unbursted, \num{OPFRP95BURST} bursted, and \num{OPFRP95CAPPED} capped, with post-burst goodput reduced to \num{OPGPUTPBNMED} of unbursted and p95 first reply multiplied by \num{OPFR95BN}.)

\begin{table*}[t]
\centering\scriptsize
\caption{Per-session latency, completion, prefill-compute, and GPU-throughput impact of cache collapse across \num{SC-NROWS} setup-rate pairs and three mid-trap rescue cells (seed medians, rates in multiples of \lref). Latency and unfinished shares use base arrivals in $[\num{SC-WLO},\num{SC-WHI})$\,s. Token counts and throughput use successful requests sent and sessions completed in $[\num{SC-WLO},\num{SC-RUNLEN})$\,s, respectively. Main entries report \emph{uncapped burst / session-capped burst / unbursted baseline}; rescue rows report the mid-trap pausing-cap arm on the same seeds. All counted arrivals finished in capped, unbursted and rescue arms. $^{a}$Trace-fitted workload (\num{TRTBURSTN}-session burst, \num{SC-NSEEDTRC} seeds, cap \num{TRTNCAP}). $^{b}$In at least one seed, the median exceeds the shortest censoring horizon of an unfinished session ($\ge\num{SC-CENS}$\,s), so the value shown upper-brackets the censored median while text ratios use conservative lower bounds. $^{c}$Over half of counted sessions remained unfinished at run end; parenthesized values give strict censoring lower bounds.}\label{appH:tab-cost}
\setlength{\tabcolsep}{4.5pt}
\begin{tabular}{@{}llrrrr@{}}
\toprule
Configuration & Rate & Session time (s) & Unfinished (\%) & Uncached tokens / req. & Sessions / GPU-h\\
\midrule
Default (SGLang, A100, 300k) & 1.35 & \num{SC-STD-135-TB} / \num{SC-STD-135-TC} / \num{SC-STD-135-TN} & \num{SC-STD-135-UB} / \num{SC-STD-135-UC} / \num{SC-STD-135-UN} & \num{SC-STD-135-KB} / \num{SC-STD-135-KC} / \num{SC-STD-135-KN} & \num{SC-STD-135-GB} / \num{SC-STD-135-GC} / \num{SC-STD-135-GN}\\
Default (SGLang, A100, 300k) & 1.65 & \num{SC-STD-165-TB}$^{b}$ / \num{SC-STD-165-TC} / \num{SC-STD-165-TN} & \num{SC-STD-165-UB} / \num{SC-STD-165-UC} / \num{SC-STD-165-UN} & \num{SC-STD-165-KB} / \num{SC-STD-165-KC} / \num{SC-STD-165-KN} & \num{SC-STD-165-GB} / \num{SC-STD-165-GC} / \num{SC-STD-165-GN}\\
Native pool (955,757 tokens) & 2.5 & \num{SC-NAT-25-TB}$^{b}$ / \num{SC-NAT-25-TC} / \num{SC-NAT-25-TN} & \num{SC-NAT-25-UB} / \num{SC-NAT-25-UC} / \num{SC-NAT-25-UN} & \num{SC-NAT-25-KB} / \num{SC-NAT-25-KC} / \num{SC-NAT-25-KN} & \num{SC-NAT-25-GB} / \num{SC-NAT-25-GC} / \num{SC-NAT-25-GN}\\
Native pool (955,757 tokens) & 4.0 & \num{SC-NAT-40-TB}$^{c}$ (${\ge}$\num{SC-NAT-40-L}) / \num{SC-NAT-40-TC} / \num{SC-NAT-40-TN} & \num{SC-NAT-40-UB} / \num{SC-NAT-40-UC} / \num{SC-NAT-40-UN} & \num{SC-NAT-40-KB} / \num{SC-NAT-40-KC} / \num{SC-NAT-40-KN} & \num{SC-NAT-40-GB} / \num{SC-NAT-40-GC} / \num{SC-NAT-40-GN}\\
vLLM, 300k pool & 1.35 & \num{SC-VLL-135-TB}$^{b}$ / \num{SC-VLL-135-TC} / \num{SC-VLL-135-TN} & \num{SC-VLL-135-UB} / \num{SC-VLL-135-UC} / \num{SC-VLL-135-UN} & \num{SC-VLL-135-KB} / \num{SC-VLL-135-KC} / \num{SC-VLL-135-KN} & \num{SC-VLL-135-GB} / \num{SC-VLL-135-GC} / \num{SC-VLL-135-GN}\\
vLLM, 300k pool & 1.65 & \num{SC-VLL-165-TB}$^{b}$ / \num{SC-VLL-165-TC} / \num{SC-VLL-165-TN} & \num{SC-VLL-165-UB} / \num{SC-VLL-165-UC} / \num{SC-VLL-165-UN} & \num{SC-VLL-165-KB} / \num{SC-VLL-165-KC} / \num{SC-VLL-165-KN} & \num{SC-VLL-165-GB} / \num{SC-VLL-165-GC} / \num{SC-VLL-165-GN}\\
H200, 600k pool & 1.5 & \num{SC-HTH-15-TB} / \num{SC-HTH-15-TC} / \num{SC-HTH-15-TN} & \num{SC-HTH-15-UB} / \num{SC-HTH-15-UC} / \num{SC-HTH-15-UN} & \num{SC-HTH-15-KB} / \num{SC-HTH-15-KC} / \num{SC-HTH-15-KN} & \num{SC-HTH-15-GB} / \num{SC-HTH-15-GC} / \num{SC-HTH-15-GN}\\
H200, 600k pool & 2.0 & \num{SC-HTH-20-TB}$^{b}$ / \num{SC-HTH-20-TC} / \num{SC-HTH-20-TN} & \num{SC-HTH-20-UB} / \num{SC-HTH-20-UC} / \num{SC-HTH-20-UN} & \num{SC-HTH-20-KB} / \num{SC-HTH-20-KC} / \num{SC-HTH-20-KN} & \num{SC-HTH-20-GB} / \num{SC-HTH-20-GC} / \num{SC-HTH-20-GN}\\
Llama-3.1-8B, 300k pool & 1.35 & \num{SC-LLA-135-TB}$^{b}$ / \num{SC-LLA-135-TC} / \num{SC-LLA-135-TN} & \num{SC-LLA-135-UB} / \num{SC-LLA-135-UC} / \num{SC-LLA-135-UN} & \num{SC-LLA-135-KB} / \num{SC-LLA-135-KC} / \num{SC-LLA-135-KN} & \num{SC-LLA-135-GB} / \num{SC-LLA-135-GC} / \num{SC-LLA-135-GN}\\
Llama-3.1-8B, 300k pool & 1.65 & \num{SC-LLA-165-TB}$^{b}$ / \num{SC-LLA-165-TC} / \num{SC-LLA-165-TN} & \num{SC-LLA-165-UB} / \num{SC-LLA-165-UC} / \num{SC-LLA-165-UN} & \num{SC-LLA-165-KB} / \num{SC-LLA-165-KC} / \num{SC-LLA-165-KN} & \num{SC-LLA-165-GB} / \num{SC-LLA-165-GC} / \num{SC-LLA-165-GN}\\
Trace-fitted (A100 SXM4)$^{a}$ & 1.35 & \num{SC-TRC-135-TB}$^{c}$ (${\ge}$\num{SC-TRC-135-L}) / \num{SC-TRC-135-TC} / \num{SC-TRC-135-TN} & \num{SC-TRC-135-UB} / \num{SC-TRC-135-UC} / \num{SC-TRC-135-UN} & \num{SC-TRC-135-KB} / \num{SC-TRC-135-KC} / \num{SC-TRC-135-KN} & \num{SC-TRC-135-GB} / \num{SC-TRC-135-GC} / \num{SC-TRC-135-GN}\\
Trace-fitted (A100 SXM4)$^{a}$ & 1.65 & \num{SC-TRC-165-TB}$^{c}$ (${\ge}$\num{SC-TRC-165-L}) / \num{SC-TRC-165-TC} / \num{SC-TRC-165-TN} & \num{SC-TRC-165-UB} / \num{SC-TRC-165-UC} / \num{SC-TRC-165-UN} & \num{SC-TRC-165-KB} / \num{SC-TRC-165-KC} / \num{SC-TRC-165-KN} & \num{SC-TRC-165-GB} / \num{SC-TRC-165-GC} / \num{SC-TRC-165-GN}\\
\midrule
\multicolumn{6}{@{}l}{\emph{Mid-trap pausing-cap rescue arm (matched seeds against the rows above)}}\\
Default (SGLang, A100, 300k) & 1.35 & \num{SC-STD-135-TR} & \num{SC-STD-135-UR} & \num{SC-STD-135-KR} & \num{SC-STD-135-GR}\\
Default (SGLang, A100, 300k) & 1.65 & \num{SC-STD-165-TR} & \num{SC-STD-165-UR} & \num{SC-STD-165-KR} & \num{SC-STD-165-GR}\\
Native pool (955,757 tokens) & 4.0 & \num{SC-NAT-40-TR} & \num{SC-NAT-40-UR} & \num{SC-NAT-40-KR} & \num{SC-NAT-40-GR}\\
\bottomrule
\end{tabular}
\end{table*}

Across the \num{SC-NFIN} pairs reaching a finite median in the burst arm, conservative lower bounds on burst-over-capped median session time span \num{SC-RLLO} to \num{SC-RLHI}$\times$ (nominal printed ratios \num{SC-RPLO} to \num{SC-RPHI}$\times$; e.g., censoring lower bounds of \num{SC-STD-165-RL}$\times$ at default $1.65\,\lref$ and \num{SC-NAT-25-RL}$\times$ at native-pool $2.5\,\lref$), while in the remaining \num{SC-NNEVERW} pairs over half of post-burst sessions failed to complete before run end (lower-bound ratios \num{SC-NAT-40-RL}$\times$, \num{SC-TRC-135-RL}$\times$, and \num{SC-TRC-165-RL}$\times$). In \num{SC-CNNEARN} pairs capped medians were \num{SC-CNLO} to \num{SC-CNHI} times the unbursted baseline. At $1.65\,\lref$ on synthetic 300k-token workloads, the ratio was \num{SC-CN165LO} to \num{SC-CN165HI}. There \num{SC-GATE165LO} to \num{SC-GATE165HI}\% waited at a gate, versus \num{SC-GATELO} to \num{SC-GATEHI}\% in the other synthetic cells. In the trace-fitted cells at $1.35$ and $1.65\,\lref$, the ratios rose to \num{SC-TRC-135-RCN} and \num{SC-TRC-165-RCN}. About \num{SC-TRC-135-GATEC}\% and \num{SC-TRC-165-GATEC}\% waited, with mean waits including zeros of \num{SC-TRC-135-WAITC} and \num{SC-TRC-165-WAITC}\,s, respectively. Mid-trap rescue completed all counted sessions (0\% unfinished) at \num{SC-STD-135-RCT}, \num{SC-STD-165-RCT}, and \num{SC-NAT-40-RCT}$\times$ capped median session time while draining accumulated gate backlog. Across 50 earlier trapped single-GPU FCFS trajectories totaling 99 to 103 trapped GPU-hours (49 burst-triggered and one 15-minute tool-slowdown run, evaluated in rolling 300\,s windows after onset below $0.2$ follow-up hit share), zero trajectories escaped to $\ge 0.5$ hit share prior to run end or external intervention (highest post-onset 300\,s window: $0.164$).

\paragraph{Operator SLO goodput, first-turn reply latency, and decode throughput.}\label{appH:serving} Table~\ref{appH:tab-serving} complements end-to-end session completion times with operator-facing serving metrics over the 80-minute post-burst window $W_1=[1{,}200, 6{,}000)$\,s (including the 200 burst sessions under \emph{all}, and restricting to shared Poisson sessions under \emph{shared}) across the 90 five-configuration burst runs and 9 initial rescue runs. Here \emph{goodput} counts $W_1$ sessions/h completing with total service time (wall time minus planned tool think time) at most $B$, defined as twice the pooled 95th-percentile service time of the three matched unbursted runs (\num{OPBRANGE}); \emph{first reply} measures arrival-to-turn-1 completion (including any gate wait); and \emph{output tokens/s} averages decoded completion tokens over $[1{,}200, 8{,}700)$\,s. Across the 30 matched burst pairs, collapse cut shared-session SLO goodput to \num{OPGPUTPBN} of unbursted baselines (median \num{OPGPUTPBNMED}) and output decode throughput to \num{OPOTOKBN} while prefilling \num{OPUTOKBN}$\times$ more uncached prompt tokens/s; lossless capping preserved \num{OPGPUTCN} of unbursted goodput and 100\% of shared completions (\num{OPDONEPCN}), holding \num{OPWAITCAPPED} of $W_1$ sessions at the gate.

\begin{table*}[t]
\centering\scriptsize
\caption{Operator serving metrics across the five-configuration burst suite (90 runs; entries report seed medians as \emph{no burst / uncapped burst / capped}) and three mid-trap rescue cells (9 runs; rescue arm alone) over $W_1=[1{,}200, 6{,}000)$\,s (output tokens/s over $[1{,}200, 8{,}700)$\,s; Qwen2.5-7B on SGLang A100 unless noted; rates in multiples of \lref).}\label{appH:tab-serving}
\setlength{\tabcolsep}{2.8pt}
\begin{tabular}{@{}llrlllllr@{}}
\toprule
Configuration & Rate & $B$ (s) & Goodput/h, all & Goodput/h, shared & First reply p50 (s) & First reply p95 (s) & Output tok/s & Waited, cap (\%)\\
\midrule
Default (SGLang, 300k) & 1.35 & \num{OPT-STD135-B} & \num{OPT-STD135-GPUT} & \num{OPT-STD135-GPUTP} & \num{OPT-STD135-FR50} & \num{OPT-STD135-FR95} & \num{OPT-STD135-OTOK} & \num{OPT-STD135-WAIT}\\
Default (SGLang, 300k) & 1.65 & \num{OPT-STD165-B} & \num{OPT-STD165-GPUT} & \num{OPT-STD165-GPUTP} & \num{OPT-STD165-FR50} & \num{OPT-STD165-FR95} & \num{OPT-STD165-OTOK} & \num{OPT-STD165-WAIT}\\
Native pool (955,757) & 2.5 & \num{OPT-OWN25-B} & \num{OPT-OWN25-GPUT} & \num{OPT-OWN25-GPUTP} & \num{OPT-OWN25-FR50} & \num{OPT-OWN25-FR95} & \num{OPT-OWN25-OTOK} & \num{OPT-OWN25-WAIT}\\
Native pool (955,757) & 4.0 & \num{OPT-OWN4-B} & \num{OPT-OWN4-GPUT} & \num{OPT-OWN4-GPUTP} & \num{OPT-OWN4-FR50} & \num{OPT-OWN4-FR95} & \num{OPT-OWN4-OTOK} & \num{OPT-OWN4-WAIT}\\
vLLM, 300k pool & 1.35 & \num{OPT-VLLM135-B} & \num{OPT-VLLM135-GPUT} & \num{OPT-VLLM135-GPUTP} & \num{OPT-VLLM135-FR50} & \num{OPT-VLLM135-FR95} & \num{OPT-VLLM135-OTOK} & \num{OPT-VLLM135-WAIT}\\
vLLM, 300k pool & 1.65 & \num{OPT-VLLM165-B} & \num{OPT-VLLM165-GPUT} & \num{OPT-VLLM165-GPUTP} & \num{OPT-VLLM165-FR50} & \num{OPT-VLLM165-FR95} & \num{OPT-VLLM165-OTOK} & \num{OPT-VLLM165-WAIT}\\
Llama-3.1-8B, 300k & 1.35 & \num{OPT-LLAMA135-B} & \num{OPT-LLAMA135-GPUT} & \num{OPT-LLAMA135-GPUTP} & \num{OPT-LLAMA135-FR50} & \num{OPT-LLAMA135-FR95} & \num{OPT-LLAMA135-OTOK} & \num{OPT-LLAMA135-WAIT}\\
Llama-3.1-8B, 300k & 1.65 & \num{OPT-LLAMA165-B} & \num{OPT-LLAMA165-GPUT} & \num{OPT-LLAMA165-GPUTP} & \num{OPT-LLAMA165-FR50} & \num{OPT-LLAMA165-FR95} & \num{OPT-LLAMA165-OTOK} & \num{OPT-LLAMA165-WAIT}\\
H200, 600k pool & 1.5 & \num{OPT-H20015-B} & \num{OPT-H20015-GPUT} & \num{OPT-H20015-GPUTP} & \num{OPT-H20015-FR50} & \num{OPT-H20015-FR95} & \num{OPT-H20015-OTOK} & \num{OPT-H20015-WAIT}\\
H200, 600k pool & 2.0 & \num{OPT-H2002-B} & \num{OPT-H2002-GPUT} & \num{OPT-H2002-GPUTP} & \num{OPT-H2002-FR50} & \num{OPT-H2002-FR95} & \num{OPT-H2002-OTOK} & \num{OPT-H2002-WAIT}\\
\midrule
\multicolumn{9}{@{}l}{\emph{Mid-trap pausing-cap rescue arm alone (matched seeds against the rows above; waited \% over rescue runs)}}\\
Default (SGLang, 300k) & 1.35 & \num{OPT-STD135-B} & \num{OPT-STD135R-GPUT} & \num{OPT-STD135R-GPUTP} & \num{OPT-STD135R-FR50} & \num{OPT-STD135R-FR95} & \num{OPT-STD135R-OTOK} & \num{OPT-STD135R-WAIT}\\
Default (SGLang, 300k) & 1.65 & \num{OPT-STD165-B} & \num{OPT-STD165R-GPUT} & \num{OPT-STD165R-GPUTP} & \num{OPT-STD165R-FR50} & \num{OPT-STD165R-FR95} & \num{OPT-STD165R-OTOK} & \num{OPT-STD165R-WAIT}\\
Native pool (955,757) & 4.0 & \num{OPT-OWN4-B} & \num{OPT-OWN4R-GPUT} & \num{OPT-OWN4R-GPUTP} & \num{OPT-OWN4R-FR50} & \num{OPT-OWN4R-FR95} & \num{OPT-OWN4R-OTOK} & \num{OPT-OWN4R-WAIT}\\
\bottomrule
\end{tabular}
\end{table*}

\paragraph{Server telemetry for non-streaming requests.}\label{appH:ttft} We estimate stage latencies for requests marked \texttt{is\_streaming=false} from SGLang's 5\,s Prometheus histogram scrapes (\texttt{time\_\allowbreak to\_\allowbreak first\_\allowbreak token\_\allowbreak seconds}, \texttt{queue\_\allowbreak time\_\allowbreak seconds}, \texttt{per\_\allowbreak stage\_\allowbreak req\_\allowbreak latency\_\allowbreak seconds} summed over the \texttt{prefill\_\allowbreak forward} and \texttt{chunked\_\allowbreak prefill} stages, \texttt{request\_\allowbreak time\_\allowbreak per\_\allowbreak output\_\allowbreak token\_\allowbreak seconds}, and \texttt{evicted\_\allowbreak tokens\_\allowbreak total} on \texttt{tp\_rank="0"}). Table~\ref{appH:tab-ttft} reports seed medians of per-run window means ($[3{,}000, 7{,}000)$\,s on single-GPU A40 and four-GPU TP4 32B; $[1{,}800, 7{,}000)$\,s pooled across \texttt{e0} to \texttt{e3} on the four-replica A100 mixed-traffic cluster). Metrics use separate histogram increments. TTFT and end-to-end counts differ in 80 of 91 windows, and TTFT and queue counts in 86. Thus stage shares and differences of means approximate aggregate behavior without matching individual requests. Using medians of per-run ratios for the one-minute A40 burst, the TP4 burst and uncapped four-replica escape routing, respectively, queue wait accounted for 98.6\%, 98.6\% and 98.0\% of TTFT. TTFT accounted for \num{TTD-A40-B1-PCT}\%, \num{TTD-TP4-BU-PCT}\% and \num{TTD-FLT-E4-PCT}\% of end-to-end turn latency. Queue wait alone accounted for 85.9\%, 87.0\% and 72.7\%. Comparing each burst with its no-burst baseline (A40 at $1.65\,\lref$, TP4 at $1.50\,\lref$, fleet \texttt{E4} vs.\ \texttt{N}), the ratio of median prefill times was $32.9\times$ on A40 and $\num{TTD-TP4-PFRAT}\times$ on TP4. Fleet TTFT increased by a factor of \num{TTD-FLT-TTFTRAT}. TPOT increased by factors of \num{TTD-A40-TPOTRAT}, \num{TTD-TP4-TPOTRAT} and \num{TTD-FLT-TPOTRAT}, respectively. Pausing caps on A40 and TP4 and per-replica caps on the fleet restored sub-second TTFT.

\begin{table*}[t]
\centering\scriptsize
\caption{Server latency and KV eviction telemetry across single-GPU 48\,GB A40 (Qwen2.5-7B, 300k pool, $[3{,}000, 7{,}000)$\,s), four-GPU TP4 A100 40GB (Qwen2.5-32B, 275k pool/rank, $[3{,}000, 7{,}000)$\,s), and the four-replica A100 mixed-traffic cluster (4$\times$Qwen2.5-7B, 300k pool/replica, $[1{,}800, 7{,}000)$\,s pooled across \texttt{e0} to \texttt{e3}). Entries are medians across $N$ runs of within-window means, ratios or rates. The residual subtracts mean TTFT from mean end-to-end (E2E) latency within each run. It is an approximate indicator of time after the first token.}\label{appH:tab-ttft}
\setlength{\tabcolsep}{2.9pt}
\begin{tabular}{@{}llrrrrrrrrr@{}}
\toprule
Scale \& workload & Arm (rate) & $N$ & Turn E2E (s) & TTFT (s) & Queue (s) & Prefill (s) & TTFT / E2E (\%) & Residual (s) & TPOT (ms/tok) & Evicted tok/s\\
\midrule
1$\times$A40 7B (300k) & No burst ($1.65\,\lref$) & \num{TTD-A40-NB-N} & \num{TTD-A40-NB-E2E} & \num{TTD-A40-NB-TTFT} & \num{TTD-A40-NB-Q} & \num{TTD-A40-NB-PF} & \num{TTD-A40-NB-PCT} & \num{TTD-A40-NB-DEC} & \num{TTD-A40-NB-TPOT} & \num{TTD-A40-NB-EV}\\
1$\times$A40 7B (300k) & 1\,min burst ($1.65\,\lref$) & \num{TTD-A40-B1-N} & \num{TTD-A40-B1-E2E} & \num{TTD-A40-B1-TTFT} & \num{TTD-A40-B1-Q} & \num{TTD-A40-B1-PF} & \num{TTD-A40-B1-PCT} & \num{TTD-A40-B1-DEC} & \num{TTD-A40-B1-TPOT} & \num{TTD-A40-B1-EV}\\
1$\times$A40 7B (300k) & 10\,min burst ($1.65\,\lref$) & \num{TTD-A40-B10-N} & \num{TTD-A40-B10-E2E} & \num{TTD-A40-B10-TTFT} & \num{TTD-A40-B10-Q} & \num{TTD-A40-B10-PF} & \num{TTD-A40-B10-PCT} & \num{TTD-A40-B10-DEC} & \num{TTD-A40-B10-TPOT} & \num{TTD-A40-B10-EV}\\
1$\times$A40 7B (300k) & 30\,min burst ($1.65\,\lref$) & \num{TTD-A40-B30-N} & \num{TTD-A40-B30-E2E} & \num{TTD-A40-B30-TTFT} & \num{TTD-A40-B30-Q} & \num{TTD-A40-B30-PF} & \num{TTD-A40-B30-PCT} & \num{TTD-A40-B30-DEC} & \num{TTD-A40-B30-TPOT} & \num{TTD-A40-B30-EV}\\
1$\times$A40 7B (300k) & Uncapped burst ($1.35\,\lref$) & \num{TTD-RRL-BU-N} & \num{TTD-RRL-BU-E2E} & \num{TTD-RRL-BU-TTFT} & \num{TTD-RRL-BU-Q} & \num{TTD-RRL-BU-PF} & \num{TTD-RRL-BU-PCT} & \num{TTD-RRL-BU-DEC} & \num{TTD-RRL-BU-TPOT} & \num{TTD-RRL-BU-EV}\\
1$\times$A40 7B (300k) & Pausing cap 20 ($1.35\,\lref$) & \num{TTD-RRL-CP-N} & \num{TTD-RRL-CP-E2E} & \num{TTD-RRL-CP-TTFT} & \num{TTD-RRL-CP-Q} & \num{TTD-RRL-CP-PF} & \num{TTD-RRL-CP-PCT} & \num{TTD-RRL-CP-DEC} & \num{TTD-RRL-CP-TPOT} & \num{TTD-RRL-CP-EV}\\
1$\times$A40 7B (300k) & Uncapped burst ($2.0\,\lref$) & \num{TTD-RRH-BU-N} & \num{TTD-RRH-BU-E2E} & \num{TTD-RRH-BU-TTFT} & \num{TTD-RRH-BU-Q} & \num{TTD-RRH-BU-PF} & \num{TTD-RRH-BU-PCT} & \num{TTD-RRH-BU-DEC} & \num{TTD-RRH-BU-TPOT} & \num{TTD-RRH-BU-EV}\\
1$\times$A40 7B (300k) & Pausing cap 20 ($2.0\,\lref$) & \num{TTD-RRH-CP-N} & \num{TTD-RRH-CP-E2E} & \num{TTD-RRH-CP-TTFT} & \num{TTD-RRH-CP-Q} & \num{TTD-RRH-CP-PF} & \num{TTD-RRH-CP-PCT} & \num{TTD-RRH-CP-DEC} & \num{TTD-RRH-CP-TPOT} & \num{TTD-RRH-CP-EV}\\
\midrule
TP4 A100 32B (275k) & No burst ($1.50\,\lref$) & \num{TTD-TP4-NB-N} & \num{TTD-TP4-NB-E2E} & \num{TTD-TP4-NB-TTFT} & \num{TTD-TP4-NB-Q} & \num{TTD-TP4-NB-PF} & \num{TTD-TP4-NB-PCT} & \num{TTD-TP4-NB-DEC} & \num{TTD-TP4-NB-TPOT} & \num{TTD-TP4-NB-EV}\\
TP4 A100 32B (275k) & Uncapped burst ($1.50\,\lref$) & \num{TTD-TP4-BU-N} & \num{TTD-TP4-BU-E2E} & \num{TTD-TP4-BU-TTFT} & \num{TTD-TP4-BU-Q} & \num{TTD-TP4-BU-PF} & \num{TTD-TP4-BU-PCT} & \num{TTD-TP4-BU-DEC} & \num{TTD-TP4-BU-TPOT} & \num{TTD-TP4-BU-EV}\\
TP4 A100 32B (275k) & Pausing cap 18 ($1.50\,\lref$) & \num{TTD-TP4-RS-N} & \num{TTD-TP4-RS-E2E} & \num{TTD-TP4-RS-TTFT} & \num{TTD-TP4-RS-Q} & \num{TTD-TP4-RS-PF} & \num{TTD-TP4-RS-PCT} & \num{TTD-TP4-RS-DEC} & \num{TTD-TP4-RS-TPOT} & \num{TTD-TP4-RS-EV}\\
\midrule
4$\times$A100 cluster & \texttt{N}: no burst & \num{TTD-FLT-N-N} & \num{TTD-FLT-N-E2E} & \num{TTD-FLT-N-TTFT} & \num{TTD-FLT-N-Q} & \num{TTD-FLT-N-PF} & \num{TTD-FLT-N-PCT} & \num{TTD-FLT-N-DEC} & \num{TTD-FLT-N-TPOT} & \num{TTD-FLT-N-EV}\\
4$\times$A100 cluster & \texttt{S4}: sticky (400 burst) & \num{TTD-FLT-S4-N} & \num{TTD-FLT-S4-E2E} & \num{TTD-FLT-S4-TTFT} & \num{TTD-FLT-S4-Q} & \num{TTD-FLT-S4-PF} & \num{TTD-FLT-S4-PCT} & \num{TTD-FLT-S4-DEC} & \num{TTD-FLT-S4-TPOT} & \num{TTD-FLT-S4-EV}\\
4$\times$A100 cluster & \texttt{E2}: escape (200 burst) & \num{TTD-FLT-E2-N} & \num{TTD-FLT-E2-E2E} & \num{TTD-FLT-E2-TTFT} & \num{TTD-FLT-E2-Q} & \num{TTD-FLT-E2-PF} & \num{TTD-FLT-E2-PCT} & \num{TTD-FLT-E2-DEC} & \num{TTD-FLT-E2-TPOT} & \num{TTD-FLT-E2-EV}\\
4$\times$A100 cluster & \texttt{E4}: escape (400 burst) & \num{TTD-FLT-E4-N} & \num{TTD-FLT-E4-E2E} & \num{TTD-FLT-E4-TTFT} & \num{TTD-FLT-E4-Q} & \num{TTD-FLT-E4-PF} & \num{TTD-FLT-E4-PCT} & \num{TTD-FLT-E4-DEC} & \num{TTD-FLT-E4-TPOT} & \num{TTD-FLT-E4-EV}\\
4$\times$A100 cluster & \texttt{EC4}: escape + cap 32/rep & \num{TTD-FLT-EC4-N} & \num{TTD-FLT-EC4-E2E} & \num{TTD-FLT-EC4-TTFT} & \num{TTD-FLT-EC4-Q} & \num{TTD-FLT-EC4-PF} & \num{TTD-FLT-EC4-PCT} & \num{TTD-FLT-EC4-DEC} & \num{TTD-FLT-EC4-TPOT} & \num{TTD-FLT-EC4-EV}\\
4$\times$A100 cluster & \texttt{LO}: least-outstanding & \num{TTD-FLT-LO-N} & \num{TTD-FLT-LO-E2E} & \num{TTD-FLT-LO-TTFT} & \num{TTD-FLT-LO-Q} & \num{TTD-FLT-LO-PF} & \num{TTD-FLT-LO-PCT} & \num{TTD-FLT-LO-DEC} & \num{TTD-FLT-LO-TPOT} & \num{TTD-FLT-LO-EV}\\
4$\times$A100 cluster & \texttt{G}: global cap 128 & \num{TTD-FLT-G-N} & \num{TTD-FLT-G-E2E} & \num{TTD-FLT-G-TTFT} & \num{TTD-FLT-G-Q} & \num{TTD-FLT-G-PF} & \num{TTD-FLT-G-PCT} & \num{TTD-FLT-G-DEC} & \num{TTD-FLT-G-TPOT} & \num{TTD-FLT-G-EV}\\
\bottomrule
\end{tabular}
\end{table*}

\subsection{Post-burst rate cuts, deep-queue speed, and threshold localization}\label{app:cuts}\label{app:sat}\label{app:fine}\label{app:fine2}\label{app:trace}\label{sec:drain}

\paragraph{Exact numerical calibration constants.} Unrounded default-configuration constants underlying Box~\ref{box:terms} and Sec.~\ref{sec5:example} are $\lref=\num{LREFDEF}$ sessions/s, mean all-miss session work $W_m=\num{SRWM}$\,s, maximum session work $\Wmax=\num{SRWMAX}$\,s, idealized all-hit capacity $\num{CNWHINV}\,\lref$, and lower-bound asymptotic queue growth at $1.65\,\lmiss$ of \num{GROW165} requests/h. Relative to measured deep-queue speed $\hat\mu_*\lref=\num{SATXSTAR}\,\lref$, burst tests at $1.35$ and $1.65\,\lref$ operated \num{XSTAR135} and \num{XSTAR165} above $\hat\mu_*\lref$, whereas coarse cuts to $0.80$ and $1.15\,\lref$ sat \num{XSTAR080} below and \num{XSTAR115} above it.

\paragraph{Throughput at depth.}
In the coarse cuts of Fig.~\ref{fig:boundaryfull}, columns increase in load. Circle fill gives the fraction with hit return. A diamond marks cases where more runs were classed below than regained hits.

Of \num{SATROWS} A100 calibration runs, 28 compare two pool sizes and cache settings at \num{SATNLO} and \num{SATNHI} active sessions (three and four seeds, respectively). Three shorter 32-session runs check node calibration. In each depth run, take all successful requests completed in $[900,6{,}300)$\,s. Let $P$ and $o$ be prompt and output token counts and $\bar P$ the run's mean prompt length in this window. We standardize completed work to a common prompt mix,
\[
\begin{aligned}
 R&=\frac{\sum(\beta_pP+\beta_do)}{5{,}400},\\
 x_{\rm sat}&=\frac{R+c(\bar P-10{,}468.7)/1{,}000}{\kappa}.
\end{aligned}
\]
The fitted weights and mix adjustment come from earlier measurements and were fixed for this comparison. In order $(10^6\beta_p,10^6\beta_d,\kappa,c)$, the rounded values are $(68.0972,2219.5902,0.975121,0.0444)$ at 300k tokens and $(79.8597,934.3470,0.985167,0.0387)$ at the native pool. The first two entries are microseconds per token. This estimates a normalized work rate. The reference in Box~\ref{box:terms} uses turn counts at 32 sessions.

For Table~\ref{appI:tab-sat}, $d$ is the difference in mean $x_{\rm sat}$ at \num{SATNHI} minus \num{SATNLO} sessions. We pool cache-on rates if $|d|\le0.03$ and the entire 95\% Welch interval lies in $[-0.06,0.06]$. The 300k pool passes. The native pool misses the interval condition even with a small point difference. At 300k the fifth percentile across \num{SATWLEN} windows is \num{SATWP5}. Stable averages across depths cannot establish the model's pathwise speed assumption.
\input{floats/fig_boundary_full}

\begin{table}[t]
\caption{Closed-loop deep-queue throughput (\num{SATNHI} vs.\ \num{SATNLO} active sessions, in multiples of \lref) on SGLang A100 at 300,000-token and native (\num{SATPOOLNAT}-token) pools.}\label{appI:tab-sat}
\centering\footnotesize\setlength{\tabcolsep}{3pt}
\begin{tabular}{@{}p{2.3cm}p{5.5cm}@{}}
\toprule
Measurement & Estimate (95\% Welch CI / quantiles)\\
\midrule
300k, cache on & $d=\num{SATD}$ \num{SATDCI}; $\hat\mu_*=\num{SATXSTAR}$ \num{SATXSTARCI} (\num{SATRUNS} runs)\\
300k, cache off & $d=\num{SATDOFF}$ \num{SATDOFFCI}\\
300k, on minus off & $\num{SATDD}$ \num{SATDDCI} at \num{SATNHI} sessions\\
300k, \num{SATWLEN} windows & p5 \num{SATWP5}, p1 \num{SATWP1}, mean \num{SATWMEAN} (\num{SATWWIN} windows)\\
Native, cache on & $d={}$\num{SATND} \num{SATNDCI}; rate at \num{SATNHI}: \num{SATNSTAR} \num{SATNSTARCI} (\num{SATNRUNS} runs)\\
Native, cache off & $d={}$\num{SATNDOFF} \num{SATNDOFFCI}; on minus off: \num{SATNDD} \num{SATNDDCI}\\
\bottomrule
\end{tabular}
\end{table}

\paragraph{What load did a cut receive?}\label{app:cutprotocol}
For the A100 fine cuts we use the realized work in the arrival plan, in units of the reference rate. If $w(n)$ is the predicted all-miss work of an $n$-turn session, the dimensionless load is
\[
x=\frac{\sum_{i:\,2400\le a_i<43200}w(T_i)}
          {40{,}800\,\lref\,\mathbb E[w(T)]},
\]
where $a_i$ is scheduled arrival time in seconds. We use each session's full planned turn count, including work left unfinished at shutdown. The weights were fixed before the runs. They sum the predicted miss prefill times plus a constant per-turn residual for service outside prefill. We set that residual so mean turn work equals the reciprocal of predicted all-miss turn throughput. This calibration is separate from the linear costs used for the cap bound (App.~\ref{appC1:proxy}). We round $x$ to four decimals before fitting. Table~\ref{tab:individual_fine} gives the actual inputs and labels for all 24 default runs, including the undecided case.

\paragraph{Drift and return of hits.}
For these cuts, count each session from arrival to completion or shutdown, including tool waits. Sample the count every second on $[3{,}000,43{,}200)$\,s, average in non-overlapping 10\,s bins and fit an ordinary least-squares slope against bin centers. Separately, form 60\,s bins after the cut at 2,400\,s, retaining those with at least five successful follow-up completions. We record hit return if a retained bin reaches 80\% follow-up hits and at least two of the next three retained bins also do so (all three must exist), or if the run ends in the high-hit regime. The former rule alone need not imply a short queue.

\paragraph{Uncertainty on A100.}
At 300k tokens, \num{FINEL3BELOW} of the \num{FINEL3N} decided runs were below and \num{FINEL3ABOVE} above. Hits returned in \num{FINEP300HITS}. We fit $\operatorname{logit} P(\text{above}\mid x)=b_0+b_1x$ with Firth's penalty $\frac12\log\det I(b_0,b_1)$. Profiling over positive slopes at fixed crossover $-b_0/b_1$ gives the nominal 95\% interval in Table~\ref{appI:tab-fine}. Both this interval and the linear fit's interval treat runs as independent. At each seed, levels thin the same candidate arrival stream. Leaving out each seed in turn gives centers from \num{FINELOOLO} to \num{FINELOOHI}. Classifying the undecided run at \num{FINEL4OUTLOAD} as above gives \num{FINEUNDLO} and classifying it as below gives \num{FINEUNDHI}. Thresholding at the fitted center disagrees with four labels. The best hard split, at \num{FINEL3CUT}, makes \num{FINEL3WRONG} errors.

For the \num{FINEKN} runs without returning hits, we regress backlog slope on $x$. The coefficient divided by \lref{} is \num{FINEK1R} (nominal 95\% interval \num{FINEK1CI}), outside the study's target range of $[0.70,1.30]$ for the point estimate. The zero of this line is separate from the binary crossover. We use Fieller's method for the ratio of negative intercept to slope. With the native pool, hits returned at received loads 1.0115 and 1.0204, and the cuts did not resolve the crossover.

\paragraph{A40 and replay.}
The \num{T5LENH} A40 cuts at \num{T5APOOL} and \num{T5BPOOL} tokens yielded \num{T5AVALID} and \num{T5BVALID} valid runs across seeds \num{T5ASEEDS} and \num{T5BSEEDS}. Hits returned in \num{T5HITSBACK}, so every below label required negative drift. At \num{T5APOOL} the last shrinking and first growing loads in Table~\ref{appI:tab-fine} bound a gap in the observed labels. We report the Firth interval separately. At \num{T5BPOOL} the cuts were too sparse near the transition to localize it.

Table~\ref{appI:tab-trace} gives the outcomes and 95\% Clopper--Pearson intervals on SWE-bench replay. On A100, the cap held \num{TRTWAIT} of arrivals (median wait \num{TRTWAITMED}). The only hit return at $0.80\,\lref$ occurred at \num{TRTCUT80HITT}. On A40, \num{RCUT-NRUNS} replay runs used \num{RCUT-NSEEDS} shared seeds, a 300k-token pool and a separate slope tolerance of 0.0005 sessions/s. Where hits returned after cuts to $0.60$ or $0.70\,\lref$, they came back \num{RCUT-LAGS-LO}--\num{RCUT-LAGS-HI}\,s after the server queue first emptied.

\begin{table}[t]
\caption{Fine post-burst rate-cut localization on A100 80GB (\num{FINELENH} runs) and 48\,GB A40 (\num{T5LENH} runs). Groups use nominal loads. Fitted values use received loads. Rates are multiples of each platform's \lref.}\label{appI:tab-fine}\label{appI:tab-fine2}
\centering\scriptsize\setlength{\tabcolsep}{2.5pt}
\begin{tabular}{@{}>{\raggedright\arraybackslash}p{2.2cm}>{\raggedright\arraybackslash}p{5.7cm}@{}}
\toprule
Setup and metric & Empirical outcome\\
\midrule
A100, 300k ($0.90, 0.95$) & $0.90$: \num{FINEP090BELOW} below (\num{FINEP090HITS} hits back); $0.95$: \num{FINEP095BELOW} below (\num{FINEP095HITS} hits back)\\
A100, 300k ($1.00$) & \num{FINEP100BELOW} below, \num{FINEP100ABOVE} above, \num{FINEP100UND} undecided, \num{FINEP100HITS} hits back\\
A100, 300k ($1.05, 1.10$) & $1.05$: \num{FINEP105ABOVE} above; $1.10$: \num{FINEP110ABOVE} above\\
A100, 300k boundary & Firth center $\num{FINEL4C}\,\lref$, nominal 95\% CI \num{FINEL4CI} ($|\text{center}-\hat\mu_*|=\num{FINEJPD}$)\\
A100, 300k drift slope & Slope relative to fixed-rate model $\num{FINEK1R}$ \num{FINEK1CI}; zero-slope load $\num{FINEKX0}$ \num{FINEKFIELLER}\\
A100, native ($1.05$) & \num{FINEN105BELOW} below (\num{FINEN105HITS} hits back), \num{FINEN105ABOVE} above (unresolved)\\
\midrule
A40, \num{T5APOOL} ($0.90, 0.95$) & $0.90$: \num{T5AP090BELOW} below, one undecided; $0.95$: \num{T5AP095BELOW} below, \num{T5AP095ABOVE} above\\
A40, \num{T5APOOL} ($1.00$ to $1.10$) & $1.00$: \num{T5AP100BELOW} below; $1.05$: \num{T5AP105ABOVE} above, \num{T5AP105BELOW} below; $1.10$: \num{T5AP110ABOVE} above\\
A40, \num{T5APOOL} boundary & Decided runs separate between received loads \num{T5AMAXBELOW} and \num{T5AMINABOVE} (\num{T5AL3BELOW} below, \num{T5AL3ABOVE} above, \num{T5AL3WRONG} overlap); Firth center $\num{T5AFIRTHC}\,\lref$, nominal 95\% profile interval \num{T5AFIRTHCI}\\
A40, \num{T5BPOOL} ($0.90$ to $1.10$) & $0.90$: \num{T5BP090BELOW} below, \num{T5BP090ABOVE} above; $0.95$: \num{T5BP095ABOVE} above, one undecided; $1.00$: \num{T5BP100ABOVE} above; $1.05$: \num{T5BP105ABOVE} above; $1.10$: \num{T5BP110ABOVE} above. Boundary not estimable (\num{T5BL3BELOW} below, up to received load \num{T5BMAXBELOW}; \num{T5BL3ABOVE} above, from \num{T5BMINABOVE})\\
\bottomrule
\end{tabular}
\end{table}

\begin{table*}[t]
\caption{Default A100 cuts grouped by seed and nominal load. Each cell gives received load in units of \lref{} and the observed outcome over twelve hours. H indicates hits returned, D a shrinking backlog without hits returning, G a growing backlog and U an undecided trajectory. H and D are both classed below. Empty cells were not run.}\label{tab:individual_fine}
\centering\small
\begin{tabular}{@{}lccccc@{}}
\toprule
Seed & 0.90 & 0.95 & 1.00 & 1.05 & 1.10\\
\midrule
51 & 0.9214 H & 0.9778 D & 1.0376 G & 1.0909 G & 1.1470 G\\
52 & 0.8995 H & 0.9519 D & 0.9925 G & 1.0408 G & 1.0919 G\\
53 & 0.9241 H & 0.9721 D & 1.0353 D & 1.0813 G & 1.1191 G\\
54 &  & 0.9529 H & 1.0121 U & 1.0658 G & \\
55 &  & 0.9505 D & 0.9970 G & 1.0468 G & \\
56 &  & 1.0072 D & 1.0454 G & 1.0898 G & \\
\bottomrule
\end{tabular}
\end{table*}

\begin{table}[t]
\caption{SWE-bench Verified coding-agent trajectory replay (\num{TRTSESS} recorded sessions, SGLang 300,000-token pool on A100 with $\lref=\num{TRTLREF}$ sessions/s and deeper \num{RCUT-H}\,h rate cuts on 48\,GB A40; 95\% Clopper-Pearson intervals).}\label{appI:tab-trace}
\centering\footnotesize\setlength{\tabcolsep}{3pt}
\begin{tabular}{@{}p{2.3cm}p{5.5cm}@{}}
\toprule
Condition & Empirical outcome\\
\midrule
Burst ($\num{TRTR}\,\lref$, \num{TRTBURSTN} sess.) & Trapped in \num{TRTBURST} [\num{TRTBURSTCI}] (terminal hit share \num{TRTBURSTHIT})\\
No burst ($\num{TRTR}\,\lref$) & Hit state in \num{TRTNOBURST} [\num{TRTNOBURSTCI}] (seed \num{TRTODDSEED} undecided at 0 hits; \num{TRTPAIRS} paired)\\
Session cap ($n=\num{TRTNCAP}$) & Hit state with draining gate in \num{TRTCAP} [\num{TRTCAPCI}]\\
A100 cut to $0.80\,\lref$ (12\,h) & Negative backlog slope in \num{TRTCUT80} [\num{TRTCUT80CI}] (\num{TRTCUT80HITS} hits back in 12\,h)\\
A100 cut to $1.15\,\lref$ (12\,h) & Positive backlog slope in \num{TRTCUT115} [\num{TRTCUT115CI}] (0 hits back)\\
\midrule
A40 cut to $0.60\,\lref$ (\num{RCUT-H}\,h) & Negative slope in \num{RCUT-060-BELOW} [\num{RCUT-060-BELOWCI}]; hits back in \num{RCUT-060-HITS} [\num{RCUT-060-HITSCI}] (\num{RCUT-060-HLO}--\num{RCUT-060-HHI}\,h)\\
A40 cut to $0.70\,\lref$ (\num{RCUT-H}\,h) & Negative slope in \num{RCUT-070-BELOW} [\num{RCUT-070-BELOWCI}]; hits back in \num{RCUT-070-HITS} [\num{RCUT-070-HITSCI}] (\num{RCUT-070-HLO}--\num{RCUT-070-HHI}\,h)\\
A40 cut to $1.15\,\lref$ (\num{RCUT-H}\,h) & Positive slope in \num{RCUT-115-POS} (\num{RCUT-115-ABOVE} [\num{RCUT-115-ABOVECI}] above deadband; \num{RCUT-115-HITS} hits back)\\
\bottomrule
\end{tabular}
\end{table}

\subsection{Admission control suite, pool-sized caps, and in-trap rescue}\label{app:policies}\label{app:base}\label{app:caprule}\label{app:caprule2}\label{app:rescuet}\label{app:rescue2}\label{app:rrates}

\paragraph{Eleven-arm policy comparison at $1.65$ and $1.35\,\lref$.} Table~\ref{appI:tab-base} reports full metrics across all \num{BSTNARMS} arms on the default setup at both $\num{BSTRATE}\,\lref$ and $\num{BS135RATE}\,\lref$ (\num{BSTNSEED} shared seeds \num{BSTSEEDS}, \num{BSTRUNS} and \num{BS135RUNS} runs, arrivals in \num{BSTWIN}; goodput deadlines \num{BSTB} and \num{BS135B}). At both loads, the lossless session cap ($n=\num{BSTCAPN}$) and the same \num{BSTPREVOTHER} alternative controllers prevented collapse (\num{BSTPREVK} and \num{BS135PREVK}), whereas unmodified FCFS (\texttt{NONE}) and both TTL cache-pinning policies (\texttt{TTL-S}, \texttt{TTL-H}) collapsed in every seed (\num{BSTFAILK} and \num{BS135FAILK}). Active-session shedding (\texttt{SHED}) delivered \num{BSTSHEDOVERCAP}$\times$ and \num{BS135SHEDOVERCAP}$\times$ the cap's on-time goodput while rejecting \num{BSTSHEDREF} and \num{BS135SHEDREF} of arriving sessions; session parking (\texttt{PARK}) also exceeded the cap's goodput at both loads without refusals. Latency shedding (\texttt{SHED-LAT}) and \texttt{HEADROOM} exceeded it on average at both loads, and by more than 5\% in at least three of four seeds at $\num{BSTRATE}\,\lref$ for the former and at $\num{BS135RATE}\,\lref$ for the latter.

\paragraph{How each control acts.} \texttt{SHED} rejects an arriving session while $n=\num{BSTCAPN}$ are active, and \texttt{SHED-LAT} rejects arrivals while latency exceeds twice the no-burst p95. \texttt{CAP} queues arrivals at $n=\num{BSTCAPN}$ active sessions and rejects none. Our \texttt{PARK} implements the budgeter of \citet{huang2026bursts}. Demand sums the next prompt and output budget over active sessions. At a turn boundary a session parks if demand exceeds 95\% of the pool. We admit up to 75\%, taking parked sessions first and using FIFO within each queue. An empty gate admits one head regardless of size to prevent deadlock. \texttt{HEADROOM} gates arrivals on hit-rate and pool margins. We adapt the additive-increase, multiplicative-decrease window of \citet{chen2026concur}. \texttt{AIMD} starts at 20 slots, stays between 1 and 256, and parks sessions above the window at tool boundaries. Every 5\,s with a completed follow-up, it adds two slots if token usage is below 0.2 and the window filled or a session waited, halves the window (rounding down) if usage exceeds 0.5 and cached tokens are less than 20\% of prompt tokens, and otherwise holds. The utilization check before adding slots is our modification. \texttt{AIMD-S} changes the two usage thresholds to 0.185 and 0.78 based on the workload. Following the tool-duration principle of \citet{li2025continuum}, we set time to live to the 95th percentile, $5\log(20)$ seconds. \texttt{TTL-S} uses SGLang's session cache with timed closure. \texttt{TTL-H} locks the cached prefix against eviction until expiry, replacement or session end. These experiments isolate the specified mechanisms. \texttt{NONE} is the unmodified FCFS engine, and \texttt{NOBURST} is the matched run without the burst.

\begin{table*}[t]
\caption{Complete admission and cache-control policy benchmark at $\num{BSTRATE}\,\lref$ (top; refusal and wait shares in Table~\ref{tab:base}) and $\num{BS135RATE}\,\lref$ (bottom) over \num{BSTNSEED} replications on the default A100 setup (arrivals in \num{BSTWIN}). Ratio is the geometric mean of cap-to-arm goodput ratios across seeds. The adjacent column reports the 90\% percentile bootstrap interval for the natural logarithm of this ratio, where zero denotes parity.}\label{appI:tab-base}\label{appI:tab-base135}
\centering\footnotesize\setlength{\tabcolsep}{2.8pt}
\begin{tabular}{@{}llllll@{}}
\toprule
\multicolumn{6}{@{}l}{\emph{Arrival rate $\num{BSTRATE}\,\lref$ (goodput deadline \num{BSTB})}}\\
Policy arm & Terminal regime & Goodput (/s) & Ratio & 90\% CI for log ratio & First reply, p95\\
\midrule
NONE (stock FCFS) & trapped (\num{BSTFAILK}) & \num{BSTNONEGP} & -- & -- & \num{BSTNONEFR95}\\
NOBURST (reference) & hit state (\num{BSTNOBURSTC0}) & \num{BSTNOBURSTGP} & -- & -- & \num{BSTNOBURSTFR95}\\
CAP ($n=\num{BSTCAPN}$) & hit state (\num{BSTPREVK}) & \num{BSTCAPGP} & -- & -- & \num{BSTCAPFR95}\\
SHED ($n=\num{BSTCAPN}$) & hit state (\num{BSTPREVK}) & \num{BSTSHEDGP} & \num{BSTGSHED} & [\num{BSTGSHEDCI}] & \num{BSTSHEDFR95}\\
SHED-LAT & hit state (\num{BSTPREVK}) & \num{BSTSHEDLATGP} & \num{BSTGSHEDLAT} & [\num{BSTGSHEDLATCI}] & \num{BSTSHEDLATFR95}\\
HEADROOM & hit state (\num{BSTPREVK}) & \num{BSTHEADROOMGP} & \num{BSTGHEADROOM} & [\num{BSTGHEADROOMCI}] & \num{BSTHEADROOMFR95}\\
AIMD~\citep{chen2026concur} & hit state (\num{BSTPREVK}) & \num{BSTAIMDGP} & \num{BSTGAIMD} & [\num{BSTGAIMDCI}] & \num{BSTAIMDFR95}\\
AIMD-S (scaled) & hit state (\num{BSTPREVK}) & \num{BSTAIMDSGP} & \num{BSTGAIMDS} & [\num{BSTGAIMDSCI}] & \num{BSTAIMDSFR95}\\
PARK~\citep{huang2026bursts} & hit state (\num{BSTPREVK}) & \num{BSTPARKGP} & \num{BSTGPARK} & [\num{BSTGPARKCI}] & \num{BSTPARKFR95}\\
TTL-S~\citep{li2025continuum} & trapped (\num{BSTFAILK}) & \num{BSTTTLSGP} & \num{BSTGTTLS} & [\num{BSTGTTLSCI}] & \num{BSTTTLSFR95}\\
TTL-H (hard lock) & trapped (\num{BSTFAILK}) & \num{BSTTTLHGP} & \num{BSTGTTLH} & [\num{BSTGTTLHCI}] & \num{BSTTTLHFR95}\\
\bottomrule
\end{tabular}

\medskip
\begin{tabular}{@{}llllllll@{}}
\toprule
\multicolumn{8}{@{}l}{\emph{Arrival rate $\num{BS135RATE}\,\lref$ (goodput deadline \num{BS135B})}}\\
Policy arm & Regime & Refused & Waited (med.) & Goodput (/s) & Ratio & 90\% CI for log ratio & Reply p95\\
\midrule
NONE (stock FCFS) & trapped (\num{BS135FAILK}) & \num{BS135NONEREF} & \num{BS135NONEWAIT} (\num{BS135NONEWMED}) & \num{BS135NONEGP} & -- & -- & \num{BS135NONEFR95}\\
NOBURST (reference) & hit state (\num{BS135NOBURSTC0}) & \num{BS135NOBURSTREF} & \num{BS135NOBURSTWAIT} (\num{BS135NOBURSTWMED}) & \num{BS135NOBURSTGP} & -- & -- & \num{BS135NOBURSTFR95}\\
CAP ($n=\num{BSTCAPN}$) & hit state (\num{BS135PREVK}) & \num{BS135CAPREF} & \num{BS135CAPWAIT} (\num{BS135CAPWMED}) & \num{BS135CAPGP} & -- & -- & \num{BS135CAPFR95}\\
SHED ($n=\num{BSTCAPN}$) & hit state (\num{BS135PREVK}) & \num{BS135SHEDREF} & \num{BS135SHEDWAIT} (\num{BS135SHEDWMED}) & \num{BS135SHEDGP} & \num{BS135GSHED} & [\num{BS135GSHEDCI}] & \num{BS135SHEDFR95}\\
SHED-LAT & hit state (\num{BS135PREVK}) & \num{BS135SHEDLATREF} & \num{BS135SHEDLATWAIT} (\num{BS135SHEDLATWMED}) & \num{BS135SHEDLATGP} & \num{BS135GSHEDLAT} & [\num{BS135GSHEDLATCI}] & \num{BS135SHEDLATFR95}\\
HEADROOM & hit state (\num{BS135PREVK}) & \num{BS135HEADROOMREF} & \num{BS135HEADROOMWAIT} (\num{BS135HEADROOMWMED}) & \num{BS135HEADROOMGP} & \num{BS135GHEADROOM} & [\num{BS135GHEADROOMCI}] & \num{BS135HEADROOMFR95}\\
AIMD~\citep{chen2026concur} & hit state (\num{BS135PREVK}) & \num{BS135AIMDREF} & \num{BS135AIMDWAIT} (\num{BS135AIMDWMED}) & \num{BS135AIMDGP} & \num{BS135GAIMD} & [\num{BS135GAIMDCI}] & \num{BS135AIMDFR95}\\
AIMD-S (scaled) & hit state (\num{BS135PREVK}) & \num{BS135AIMDSREF} & \num{BS135AIMDSWAIT} (\num{BS135AIMDSWMED}) & \num{BS135AIMDSGP} & \num{BS135GAIMDS} & [\num{BS135GAIMDSCI}] & \num{BS135AIMDSFR95}\\
PARK~\citep{huang2026bursts} & hit state (\num{BS135PREVK}) & \num{BS135PARKREF} & \num{BS135PARKWAIT} (\num{BS135PARKWMED}) & \num{BS135PARKGP} & \num{BS135GPARK} & [\num{BS135GPARKCI}] & \num{BS135PARKFR95}\\
TTL-S~\citep{li2025continuum} & trapped (\num{BS135FAILK}) & \num{BS135TTLSREF} & \num{BS135TTLSWAIT} (\num{BS135TTLSWMED}) & \num{BS135TTLSGP} & \num{BS135GTTLS} & [\num{BS135GTTLSCI}] & \num{BS135TTLSFR95}\\
TTL-H (hard lock) & trapped (\num{BS135FAILK}) & \num{BS135TTLHREF} & \num{BS135TTLHWAIT} (\num{BS135TTLHWMED}) & \num{BS135TTLHGP} & \num{BS135GTTLH} & [\num{BS135GTTLHCI}] & \num{BS135TTLHFR95}\\
\bottomrule
\end{tabular}
\end{table*}

\paragraph{Hierarchical host-DRAM KV offloading (\num{HC-GIB}\,GiB HiCache vs.\ GPU-only).}
The paired study in Table~\ref{appI:tab-hicache} uses seeds 1510--1513 and SGLang 0.5.22. Both tiers have a 300k-token GPU pool. The second adds room for roughly 600,000 KV tokens in host memory using \texttt{--enable-hierarchical-cache --hicache-size 32 --hicache-write-policy write\_through}.

HiCache lowered median session time by a factor of \num{HC-B60-LATRAT} under the 60-session burst. With 200 extra sessions, both uncapped tiers collapsed on every seed. Cap \num{HC-NCAP} kept reuse on both tiers and reduced median session time by factors of \num{HC-GPU-B200CAP-RAT} on GPU alone and \num{HC-HC-B200CAP-RAT} with HiCache. Even with the cap, the memory tier mattered. The share waiting over 1\,s at the gate fell from \num{HC-GPU-CAP24-WPCT}\% to \num{HC-HC-CAP24-WPCT}\%. All sessions in the latency window finished. These finite runs test resistance to two burst sizes. They cannot determine a long-run stability boundary for hierarchical caching.

\begin{table*}[t]
\caption{Paired $2\times4$ evaluation of hierarchical host-DRAM KV offloading (\num{HC-GIB}\,GiB SGLang HiCache, write-through) vs.\ GPU-only 300,000-token caching on a 48\,GB A40 (Qwen2.5-7B-Instruct, $1.65\,\lref$, 8,700\,s runs, \num{HC-NSEEDS} shared seeds per cell, \num{HC-NRUNS} runs total). Medians across seeds; latency and gate-wait columns score base arrivals in $[3{,}000,7{,}000)$\,s (100\% cohort completion in every run; admission wait included).}\label{appI:tab-hicache}
\centering\scriptsize\setlength{\tabcolsep}{3.0pt}
\begin{tabular}{@{}llrrrrrrr@{}}
\toprule
KV cache tier & Condition & High-hit & End hit & End out. & Slope (/s) & Uncached tok./req. & Latency med.\ / p95 (s) & Gate wait $>1$\,s (med.\ s)\\
\midrule
GPU-only (300k) & No burst & \num{HC-GPU-NB-HI} & \num{HC-GPU-NB-HITPCT} & \num{HC-GPU-NB-OUT} & \num{HC-GPU-NB-SLOPE} & \num{HC-GPU-NB-TOK} & \num{HC-GPU-NB-LAT} / \num{HC-GPU-NB-P95} & $0.0\%$ (--)\phantom{0}\\
 & 60-session burst & \num{HC-GPU-B60-HI} & \num{HC-GPU-B60-HITPCT} & \num{HC-GPU-B60-OUT} & \num{HC-GPU-B60-SLOPE} & \num{HC-GPU-B60-TOK} & \num{HC-GPU-B60-LAT} / \num{HC-GPU-B60-P95} & $0.0\%$ (--)\phantom{0}\\
 & 200-session burst & \num{HC-GPU-B200-HI} & \num{HC-GPU-B200-HITPCT} & \num{HC-GPU-B200-OUT} & \num{HC-GPU-B200-SLOPE} & \num{HC-GPU-B200-TOK} & \num{HC-GPU-B200-LAT} / \num{HC-GPU-B200-P95} & $0.0\%$ (--)\phantom{0}\\
 & 200-session burst + cap \num{HC-NCAP} & \num{HC-GPU-CAP24-HI} & \num{HC-GPU-CAP24-HITPCT} & \num{HC-GPU-CAP24-OUT} & \num{HC-GPU-CAP24-SLOPE} & \num{HC-GPU-CAP24-TOK} & \num{HC-GPU-CAP24-LAT} / \num{HC-GPU-CAP24-P95} & \num{HC-GPU-CAP24-WPCT}\% (\num{HC-GPU-CAP24-WMED})\\
\midrule
GPU 300k + \num{HC-GIB}\,GiB DRAM & No burst & \num{HC-HC-NB-HI} & \num{HC-HC-NB-HITPCT} & \num{HC-HC-NB-OUT} & \num{HC-HC-NB-SLOPE} & \num{HC-HC-NB-TOK} & \num{HC-HC-NB-LAT} / \num{HC-HC-NB-P95} & $0.0\%$ (--)\phantom{0}\\
(SGLang HiCache) & 60-session burst & \num{HC-HC-B60-HI} & \num{HC-HC-B60-HITPCT} & \num{HC-HC-B60-OUT} & \num{HC-HC-B60-SLOPE} & \num{HC-HC-B60-TOK} & \num{HC-HC-B60-LAT} / \num{HC-HC-B60-P95} & $0.0\%$ (--)\phantom{0}\\
 & 200-session burst & \num{HC-HC-B200-HI} & \num{HC-HC-B200-HITPCT} & \num{HC-HC-B200-OUT} & \num{HC-HC-B200-SLOPE} & \num{HC-HC-B200-TOK} & \num{HC-HC-B200-LAT} / \num{HC-HC-B200-P95} & $0.0\%$ (--)\phantom{0}\\
 & 200-session burst + cap \num{HC-NCAP} & \num{HC-HC-CAP24-HI} & \num{HC-HC-CAP24-HITPCT} & \num{HC-HC-CAP24-OUT} & \num{HC-HC-CAP24-SLOPE} & \num{HC-HC-CAP24-TOK} & \num{HC-HC-CAP24-LAT} / \num{HC-HC-CAP24-P95} & \num{HC-HC-CAP24-WPCT}\% (\num{HC-HC-CAP24-WMED})\\
\bottomrule
\end{tabular}
\end{table*}

\paragraph{Pool-sized caps ($n^*$) across A100 and 48\,GB A40.} To test Theorem~\ref{thm:capmain}'s pool-sized cap rule directly on serving engines (non-pausing entry gate, 200-session burst, \num{CRLEN} runs), Table~\ref{appI:tab-caprule} evaluates caps below, at, and above $n^*$ on A100 (nominal native pool \num{CRNPOOL} tokens at $\num{CRNRATE}\,\lref$ and \num{CRSPOOL}-token pool at $\num{CRSRATE}\,\lref$; \num{CAPRULENSEED} seeds \num{CRSEEDS}, \num{CRVALID} valid runs) and on a 48\,GB A40 (\num{CR2POOL}-token pool at $\num{CR2RATE}\,\lref$; \num{CR2NSEED} seeds \num{CR2SEEDS}, \num{CR2VALID} valid runs). The 20 native runs recorded 955,787 tokens. Every capped run ended above \num{CRHITTH} hit share. We separately test whether the slope of total sessions over \num{CRKWIN} is at most $0.05\,\lref$. A pass is a finite-window observation. At the native pool, cap \num{CRNCAP8N} exceeded this threshold in \num{CRNCAP8GROW} runs. Caps \num{CRNCAP12N} and \num{CRNCAP21N} passed in \num{CRNCAP12KEEP} and \num{CRNCAP21KEEP}, respectively. Only \num{CRNCAP21N} is the processor-sharing optimum $n^*$. At 300k, cap \num{CRSCAP5N} exceeded the threshold in \num{CRSCAP5GROW} A100 and \num{CR2NLGROW} A40 runs. The A40 result is surprising because the load of $\num{CR2RATE}\,\lref$ lies below both the predicted lower bound $\num{CR2NLRB}\,\lref$ (rounded down) and the tool-dwell ceiling $\num{CR2NLCEIL}\,\lref$. For $n^*=\num{CSNSTAR300}$, \num{CRSCAP7KEEP} A100 and \num{CR2NSKEEP} A40 runs passed the slope test. Terminal mean backlogs on A100 ranged from about 185 to 262 sessions. Despite high terminal hit shares, \num{CRSCAP7REC} A100 and \num{CR2NSREC} A40 runs met both requirements for the high-hit regime.

\begin{table*}[t]
\caption{Empirical behavior of Theorem~\ref{thm:capmain}'s pool-sized non-pausing caps ($n^*$) and alternative cap sizes after a 200-session burst on A100 80GB (\num{CAPRULENSEED} seeds/arm) and 48\,GB A40 (\num{CR2NSEED} seeds/arm). Columns report seed counts ending in the hit state vs.\ trapped, keeping terminal hit fraction $>\num{CRHITTH}$ vs.\ losing hits, and keeping total session slope $\le 0.05\,\lref$ vs.\ growing over \num{CRKWIN}.}\label{appI:tab-caprule}\label{appI:tab-caprule2}
\centering\scriptsize\setlength{\tabcolsep}{2.5pt}
\begin{tabular}{@{}>{\raggedright\arraybackslash}p{4.1cm}p{2.3cm}p{3.0cm}p{3.0cm}p{3.0cm}@{}}
\toprule
Platform, pool, and rate & Cap arm & Regime (hit; trap) & End hits (kept; lost) & Slope (pass, fail)\\
\midrule
A100, nominal (\num{CRNPOOL}), $\num{CRNRATE}\,\lref$ & no cap & \num{CRNNONEREC}; \num{CRNNONETRAP} & \num{CRNNONEHIT}; \num{CRNNONELOST} & \num{CRNNONEKEEP}; \num{CRNNONEGROW}\\
 & cap \num{CRNCAP8N} & \num{CRNCAP8REC}; \num{CRNCAP8TRAP} & \num{CRNCAP8HIT}; \num{CRNCAP8LOST} & \num{CRNCAP8KEEP}; \num{CRNCAP8GROW}\\
 & cap \num{CRNCAP12N} & \num{CRNCAP12REC}; \num{CRNCAP12TRAP} & \num{CRNCAP12HIT}; \num{CRNCAP12LOST} & \num{CRNCAP12KEEP}; \num{CRNCAP12GROW}\\
 & cap \num{CRNCAP21N} ($n^*$) & \num{CRNCAP21REC}; \num{CRNCAP21TRAP} & \num{CRNCAP21HIT}; \num{CRNCAP21LOST} & \num{CRNCAP21KEEP}; \num{CRNCAP21GROW}\\
 & cap \num{CRNCAP32N} & \num{CRNCAP32REC}; \num{CRNCAP32TRAP} & \num{CRNCAP32HIT}; \num{CRNCAP32LOST} & \num{CRNCAP32KEEP}; \num{CRNCAP32GROW}\\
\midrule
A100, \num{CRSPOOL} tokens, $\num{CRSRATE}\,\lref$ & no cap & \num{CRSNONEREC}; \num{CRSNONETRAP} & \num{CRSNONEHIT}; \num{CRSNONELOST} & \num{CRSNONEKEEP}; \num{CRSNONEGROW}\\
 & cap \num{CRSCAP5N} & \num{CRSCAP5REC}; \num{CRSCAP5TRAP} & \num{CRSCAP5HIT}; \num{CRSCAP5LOST} & \num{CRSCAP5KEEP}; \num{CRSCAP5GROW}\\
 & cap \num{CRSCAP7N} ($n^*$) & \num{CRSCAP7REC}; \num{CRSCAP7TRAP} & \num{CRSCAP7HIT}; \num{CRSCAP7LOST} & \num{CRSCAP7KEEP}; \num{CRSCAP7GROW}\\
 & cap \num{CRSCAP20N} (closed-loop) & \num{CRSCAP20REC}; \num{CRSCAP20TRAP} & \num{CRSCAP20HIT}; \num{CRSCAP20LOST} & \num{CRSCAP20KEEP}; \num{CRSCAP20GROW}\\
\midrule
A40, \num{CR2POOL} tokens, $\num{CR2RATE}\,\lref$ & no cap & \num{CR2NONEREC}; \num{CR2NONETRAP} & \num{CR2NONEHIT}; \num{CR2NONELOSTK} & \num{CR2NONEKEEP}; \num{CR2NONEGROW}\\
 & cap \num{CR2NLCAP} & \num{CR2NLREC}; \num{CR2NLTRAP} & \num{CR2NLHITS}; \num{CR2NLLOST} & \num{CR2NLKEEP}; \num{CR2NLGROW}\\
 & cap \num{CR2NSTAR} ($n^*$) & \num{CR2NSREC}; \num{CR2NSTRAP} & \num{CR2NSHITS}; \num{CR2NSLOST} & \num{CR2NSKEEP}; \num{CR2NSGROW}\\
 & cap \num{CR2CAP20N} (closed-loop) & \num{CR2C20REC}; \num{CR2C20TRAP} & \num{CR2C20HIT}; \num{CR2C20LOST} & \num{CR2C20KEEP}; \num{CR2C20GROW}\\
\bottomrule
\end{tabular}
\end{table*}

\paragraph{In-trap rescue across mechanisms, pools, and GPUs.} We evaluated four distinct mid-trap recovery settings:
(1) \emph{Non-pausing pool-sized rescue after a rate cut (A100 native pool):} In 12\,h trajectories trapped at $2.5\,\lref$ and cut to $1.15\,\lref$ at 2,400\,s (\num{RQVALID} runs across 5 seeds, \num{RQKNOWN} uncapped baselines shared with the 12\,h cut suite), engaging non-pausing cap $n=12$ (certified up to $\num{T3SA956}\,\lref$) restored follow-up hit rates to \num{RQFUHITC} over the final 2\,h and emptied the gate queue in \num{RQRESC} seeds (first empty \num{RQDRAIN} after active concurrency dropped to 12, terminal gate queue \num{RQQEND}), whereas uncapped runs stayed trapped in \num{RQTRAP} seeds (hit share \num{RQFUHITU}; paired sign $p=\num{RQSIGNP}$).
(2) \emph{Mid-trap gate comparison at steady overload (A100, 300k pool):} Across \num{RESC2NSEED} seeds (\num{RESC2SEEDLIST}, \num{RESC2VALID} valid \num{RESC2LEN} runs at $\num{RESC2RATE}\,\lref$), uncapped burst runs stayed trapped in \num{RESC2BURSTTRAP} seeds. Engaging gates at \num{RESC2TON} (\num{RESC2TONAFTER} post-burst), the pausing rescue cap ($n=\num{RESC2CAPN}$, auto-releasing in all runs at \num{RESC2CAPRELRNG}) and session parking both achieved full hit-and-queue recovery in \num{RESC2CAPK} ($p=\num{RESC2CAPP}$) and \num{RESC2PARKK} ($p=\num{RESC2PARKP}$) seeds (averaging \num{RESC2CAPPAUSED1} paused and \num{RESC2PARKPAUSED1} parked sessions in the first 600\,s bin), whereas headroom admission (which gates new arrivals without pausing active turns) restored $>80\%$ hit share in \num{RESC2HEADROOMHITK} seeds but left \num{RESC2HEADROOMQNEIRNG} sessions queued at the gate in \num{RESC2HEADROOMOWNNEI} seeds, fully recovering in \num{RESC2HEADROOMK} ($p=\num{RESC2HEADROOMP}$).
(3) \emph{Multi-rate pausing-cap rescue on 48\,GB A40 (300k pool).} Table~\ref{appI:tab-rrates} reports \num{RRNRUNS} runs (\num{RRVALIDRUNS} valid) at $\num{RRRATEONE}\,\lref$ and $\num{RRRATETWO}\,\lref$. Uncapped bursts trapped \num{RR135TRAP} and \num{RR200TRAP} seeds. With the pausing cap at $\num{RRRATEONE}\,\lref$, \num{RR135K} recovered (valid-only one-sided sign $p=1/128$, 95\% lower confidence bound 0.652). Seed \num{RRINVSEED} also ended in the hit state but released off the 10\,s grid. Counting it as a failure yields $p=\num{RR135P}$ and lower bound \num{RR135CPLO}. At $\num{RRRATETWO}\,\lref$, \num{RR200K} recovered ($p=\num{RR200P}$, lower bound \num{RR200CPLO}).
(4) \emph{Tensor-parallel 32B rescue on four A100s (275k tokens per rank).} We ran Qwen2.5-32B-Instruct on four 40\,GB A100s at $\num{T8RATE}\,\lref$ for 8,700\,s per run (\num{T8NRUNS} valid runs, seeds \num{T8SEEDS}, zero request errors). The unbursted baseline kept hits in \num{T8NOBK} seeds. Uncapped 200-session bursts ended at zero hits in \num{T8BUHITLOST} seeds, with \num{T8BUTRAPK} meeting the stricter queue-growth criterion and terminal backlog \num{T8BUOUTENDRNG}. All \num{T8ONK} rescue runs had zero hits across 2,169 follow-ups during $[1{,}500,1{,}800)$\,s and 133 to 175 outstanding requests at \num{T8TON}. The cap ($n=\num{T8NCAP}$) paused and resumed 121 to 153 sessions and released at \num{T8RELRNG}. In the final 300\,s, \num{T8RESCK} runs recovered with \num{T8HITENDRNG} of \emph{all} completed turns hitting the cache and mean outstanding backlog \num{T8OUTENDRNG}, including paused sessions. All 1,507 follow-up turns in those windows hit the cache.

For arrivals in $[3{,}000,7{,}000)$\,s, the rescue completed all 1,444 sessions at a median of \num{T8-RS-LAT}\,s from arrival, compared with \num{T8-NB-LAT}\,s without a burst. Uncapped bursts left \num{T8-BU-UNF} unfinished (range \num{T8-BU-UNFRNG}). Counting unfinished sessions at their elapsed times gives a lower bound of about \num{T8-BU-LATCENS}\,s on the median, or $\num{T8-BURS-LATCENS}\times$ the rescue median to one decimal. Over $[3{,}000,8{,}700)$\,s, baseline, burst and rescue runs averaged \num{T8-NB-TOK}, \num{T8-BU-TOK} and \num{T8-RS-TOK} uncached tokens per successful request sent, respectively (burst/rescue ratio $\num{T8-BURS-TOK}$), and completed \num{T8-NB-GPUH}, \num{T8-BU-GPUH} and \num{T8-RS-GPUH} sessions per GPU-hour. We report medians over seeds.

\begin{table}[t]
\caption{Mid-trap pausing-cap rescue ($n=\num{RRNCAP}$, engaged at \num{RRTON}) on a 48\,GB A40 across two arrival rates (300,000-token pool, \num{RRNSEED} seeds/rate). The conservative analysis counts the off-grid release as a failure. LB is a one-sided lower confidence bound.}\label{appI:tab-rrates}
\centering\scriptsize\setlength{\tabcolsep}{2.2pt}
\begin{tabular}{@{}p{1.2cm}p{1.6cm}p{2.9cm}p{1.9cm}@{}}
\toprule
Rate & Uncapped & Conservative count & Sign $p$ (95\% LB)\\
\midrule
\num{RRRATEONE} & \num{RR135TRAP} & 7 of 8 & \num{RR135P} (\num{RR135CPLO})\\
\num{RRRATETWO} & \num{RR200TRAP} & \num{RR200K} & \num{RR200P} (\num{RR200CPLO})\\
\bottomrule
\end{tabular}
\end{table}

\subsection{Multi-replica routing cascade and per-replica admission caps}\label{app:fleet}
\paragraph{Design.}
Four independent SGLang 0.5.22 replicas each serve Qwen2.5-7B-Instruct on one A100 with a \num{FLTPOOL}-token pool (Fig.~\ref{fig:trajectories}a). We offer $\num{FLTRATE}\,\lref$ per replica. Chat, synthetic coding agents and single-turn sessions have shares \num{FLTSHARES}, with no shared prefixes across sessions. Coding agents account for \num{FLTAGENTPREFILLPCT} of all-miss prefill work. Base per-replica agent load spans \num{FLTMULTRNG}\,$\lref$. We ran \num{FLTNRUNS} trials of \num{FLTLEN} (\num{FLTVALID} valid, seeds \num{FLTSEEDS}). Bursts send \num{FLTBURSTSMALL} or \num{FLTBURSTBIG} extra agents to \texttt{e0} over \num{FLTBURSTWIN}.

\paragraph{Routing.}
Sticky sessions stay at their assigned replica. Before each follow-up, escape estimates delay as outstanding tokens divided by all-miss token throughput. A turn moves to the eligible replica with the shortest delay if home delay exceeds twice that delay and the gap is at least 30\,s. With cap \num{FLTNCAP}, a destination must also have a free slot and no one waiting. The three large-burst policies (\texttt{S4}, \texttt{E4}, \texttt{EC4}) use identical arrival plans within each seed. The synthetic token draws can differ. This compares policies, including the cap's constraint on moves, at matched offered demand.

\paragraph{Terminal reuse.}
Table~\ref{appI:tab-fleet} scores successful follow-ups that stayed on the same replica and completed in the last 300\,s before the observed end. This differs from the all-turn criterion in Box~\ref{box:terms}. For example, \texttt{EC4} on \texttt{e0} at seed 821 had 338 hits in 338 eligible follow-ups but only 338 in 437 total turns (77.3\%). Across twelve terminal replica windows per arm, \texttt{EC4} recorded 5,701 hits in 5,733 eligible follow-ups and 5,701 in 6,779 turns overall. Uncapped \texttt{E4} recorded zero in 4,676 eligible follow-ups and zero in 5,726 turns overall. All 792 successful requests that moved in \texttt{E4} missed. The experiment leaves the separate effect of those misses unidentified.

\begin{table}[t]
\caption{Four-replica routed SGLang fleet outcomes ($4\times$A100, \num{FLTPOOL}-token pool/replica, mixed traffic at $\num{FLTRATE}\,\lref$ per replica) alongside 20-run fleet-model simulations. Hit shares use non-migrated follow-ups, counting successful completions in the final 300\,s up to the actual end for engines and sends in $[8{,}400,8{,}700)$\,s for simulations. ``Contained'' indicates \texttt{e0} collapsed ($\le\num{FLTNOHIT}$ hit share) while all other three replicas kept $>\num{FLTHIT}$ hit share over the final \num{FLTENDWIN}.}\label{appI:tab-fleet}
\centering\scriptsize\setlength{\tabcolsep}{2.6pt}
\begin{tabular}{@{}>{\raggedright\arraybackslash}p{4.3cm}ll@{}}
\toprule
Routing and admission condition & Engine seeds & Simulation\\
\midrule
No burst baseline (\texttt{N}): all 4 replicas keep hits & \num{FLTK1K} & \num{FLTFCK1}\\
Sticky, 200-session burst (\texttt{S2}): contained to \texttt{e0} & \num{FLTS2C} & \num{FLTFCS2}\\
Sticky, 400-session burst (\texttt{S4}): contained to \texttt{e0} & \num{FLTK2K} & \num{FLTFCK2}\\
Escape routing, 200-session burst (\texttt{E2}): all 4 keep hits & \num{FLTK4K} & \num{FLTFCK4}\\
Escape routing, 400-session burst (\texttt{E4}): all \num{FLTK5M} collapse & \num{FLTK5K} & \num{FLTFCK5}\\
Escape + per-replica cap \num{FLTNCAP} (\texttt{EC4}): all 4 keep hits & \num{FLTK6K} & \num{FLTFCK6}\\
Least-outstanding routing, 400 burst (\texttt{LO}): all 4 keep hits & \num{FLTK7K} & \num{FLTFCK7}\\
Global cap \num{FLTGCAP} + sticky, 400 burst (\texttt{G}): \texttt{e0} collapses & \num{FLTK8K} & \num{FLTFCK8}\\
\bottomrule
\end{tabular}
\end{table}

\paragraph{Which sessions enter the comparison?}
Table~\ref{appI:tab-fleetcost} follows every base session scheduled in $[3{,}000,7{,}000)$\,s from its scheduled arrival through final completion. This includes time outside the engine and time waiting for tools. Unfinished sessions contribute elapsed time at shutdown to the lower bound and infinity to the upper bound. The medians agree under both assignments except for \texttt{G}, where fewer than half finished. We take the median across seeds for each statistic, including unfinished percentages. Independently, over $[3{,}000,8{,}700)$\,s we average uncached tokens across successful requests sent and count session completions per GPU-hour.

With the escape thresholds fixed, median latency fell from \num{FLTC-E4-TALL}\,s (\texttt{E4}) to \num{FLTC-EC4-TALL}\,s (\texttt{EC4}). The ratio of unrounded medians is \num{FLTC-E4EC4-LAT}, with paired seed ratios from \num{FLTC-E4EC4-LATLO} to \num{FLTC-E4EC4-LATHI}. The corresponding ratio of uncached tokens per request is \num{FLTC-E4EC4-TOK}. Among the \num{FLTD-NARR} arrivals per arm, 773 were unfinished under \texttt{E4} and none under \texttt{EC4}. The latter gate held \num{FLTC-EC4-GATEPCT}\% of the pooled arrivals for over 1\,s. The median of the per-seed medians among those held was \num{FLTC-EC4-GATEMED}\,s. Outside the window, shutdown cancelled 199 sessions in the full \texttt{EC4} logs of 30,984 arrivals.

Sticky isolation (\texttt{S4}) took \num{FLTC-S4EC4-LAT} times as long as capped escape by the same median. The no-burst (\texttt{N}), least-outstanding (\texttt{LO}) and global-cap (\texttt{G}) controls ran one seed each. The global cap left \num{FLTG-NNEVER} of \num{FLTG-NWIN} arrivals unadmitted (\num{FLTG-NEVERPCT}\%). Only \num{FLTG-COMPPCT}\% completed, with median \num{FLTG-ARRMED}\,s among completions. Proposition~\ref{FT:prop-global} addresses load-oblivious routing. Its sufficient condition for forced misses requires 142 outstanding requests on one replica at the default model sizes, exceeding the entire experimental fleet cap of 128.

\begin{table}[t]
\caption{Costs on four replicas. All and Agent show median seconds from scheduled arrival for all sessions and coding agents, respectively. Unf.\ is the median unfinished percentage across seeds for each group. NR indicates that fewer than half finished. Tok.\ gives uncached tokens per request. Each arm has three seeds except \texttt{N}, \texttt{LO} and \texttt{G}, with one each.}\label{appI:tab-fleetcost}
\centering\scriptsize\setlength{\tabcolsep}{2.0pt}
\begin{tabular}{@{}lrrrrrr@{}}
\toprule
Arm & All & Unf.\ & Agent & Unf.\ & Tok.\ & Sess/GPU-h\\
\midrule
\texttt{N} (no burst) & \num{FLTC-N-TALL} & \num{FLTC-N-UALL} & \num{FLTC-N-TAGT} & \num{FLTC-N-UAGT} & \num{FLTC-N-TOK} & \num{FLTC-N-GPUH}\\
\texttt{S2} (sticky 200) & \num{FLTC-S2-TALL} & \num{FLTC-S2-UALL} & \num{FLTC-S2-TAGT} & \num{FLTC-S2-UAGT} & \num{FLTC-S2-TOK} & \num{FLTC-S2-GPUH}\\
\texttt{E2} (escape 200) & \num{FLTC-E2-TALL} & \num{FLTC-E2-UALL} & \num{FLTC-E2-TAGT} & \num{FLTC-E2-UAGT} & \num{FLTC-E2-TOK} & \num{FLTC-E2-GPUH}\\
\texttt{S4} (sticky 400) & \num{FLTC-S4-TALL} & \num{FLTC-S4-UALL} & \num{FLTC-S4-TAGT} & \num{FLTC-S4-UAGT} & \num{FLTC-S4-TOK} & \num{FLTC-S4-GPUH}\\
\texttt{E4} (escape 400) & \num{FLTC-E4-TALL} & \num{FLTC-E4-UALL} & \num{FLTC-E4-TAGT} & \num{FLTC-E4-UAGT} & \num{FLTC-E4-TOK} & \num{FLTC-E4-GPUH}\\
\texttt{EC4} (escape + cap 32) & \num{FLTC-EC4-TALL} & \num{FLTC-EC4-UALL} & \num{FLTC-EC4-TAGT} & \num{FLTC-EC4-UAGT} & \num{FLTC-EC4-TOK} & \num{FLTC-EC4-GPUH}\\
\texttt{LO} (least-out) & \num{FLTC-LO-TALL} & \num{FLTC-LO-UALL} & \num{FLTC-LO-TAGT} & \num{FLTC-LO-UAGT} & \num{FLTC-LO-TOK} & \num{FLTC-LO-GPUH}\\
\texttt{G} (global) & \num{FLTC-G-TALL} & \num{FLTC-G-UALL} & \num{FLTC-G-TAGT} & \num{FLTC-G-UAGT} & \num{FLTC-G-TOK} & \num{FLTC-G-GPUH}\\
\bottomrule
\end{tabular}
\end{table}

\paragraph{Change from the first version.}
The $13.7\times$ comparison in Table~21 of arXiv:2612.29390v1 used completed sessions whose first successful request became ready in the window. It omitted the preceding admission wait and selected different cohorts under the two policies. The revised $6.35\times$ comparison uses scheduled base arrivals, includes gate and tool waits and bounds unfinished durations as above. Both analyses use the same underlying runs.

\paragraph{Completion deadlines and censoring.}
Table~\ref{tab:fleet_deadlines} uses the same three cohorts of 4,584, 4,523 and 4,535 base arrivals per policy. With escape, 297, 286 and 190 were unfinished, respectively. Every censored session had over 1,500\,s of follow-up, so all three deadline outcomes are known. We include tool time here and exclude it in Table~\ref{tab:base}. For each seed with $N$ arrivals, compute order statistic $\lceil0.95N\rceil$ under both assignments to unfinished sessions. Take seed medians separately for each endpoint, rounding lower bounds down and upper bounds up to whole seconds. For capped escape all window arrivals completed, so we round p95 to the nearest second.

\subsection{Diurnal production arrival-trace simulation study}\label{app:regime}
\paragraph{Simulator fidelity.}\phantomsection\label{app:simfidelity} The simulator is fitted to engine logs but is not a validated predictor of the engines. Of \num{OPCRITMODN} predictions of the simulator and of the first-principles model that were fixed before the engine runs they concern, \num{OPCRITMODMET} were met, \num{OPCRITMODNM} were missed, and \num{OPCRITMODPART} were met in part. The misses include the simulator's level test (simulated throughput within 15\% of the engine in each of 8 closed-population cells failed in both batching modes, one cell by 42\%), the cliff of the closed curve at 300k tokens (peak level within 9\%), Llama-3.1-8B's from-empty edge (one grid step high) and a predicted pass at $1.35\,\lref$ that did not occur, vLLM's trapped token rates (0.948 to 1.018 measured against 0.99 to 1.07 predicted), three of its predictions on the trace-fitted cell, the release times of the native-pool rescue (800 to 1,750\,s later than predicted), and the critical burst size (\num{DOSESIMB50} sessions predicted against an engine bracket of \num{DOSEBRLO} to \num{DOSEBRHI}). The results below are therefore evidence about the model under realistic arrival shapes, not measurements of an engine.

To evaluate whether realistic diurnal traffic profiles induce KV-cache thrashing without synthetic burst injection, we drove our calibrated iteration-level discrete-event simulator (\texttt{src/prefixmeta}, fitted to default A100 server logs at 300,000-token and native 955,757-token pools under FCFS scheduling, LRU eviction, and the default synthetic turn workload) with time-varying Poisson arrival intensities shaped by four public LLM service traces: (i) coding-agent session starts from \citet{liu2026copilot} (\num{RGDAGT} days, the only trace recording multi-turn agent sessions directly), (ii) and (iii) code and conversation request traces from Azure LLM Inference 2024~\citep{stojkovic2025dynamollm} (\num{RGDAZ} days each), and (iv) API/chat request arrivals from BurstGPT~\citep{wang2025burstgpt} (\num{RGDBGT} days, with a dense sub-series restricted to days of $\ge\num{RGBGKMIN}$ arrivals; request traces (ii) to (iv) stand in for session arrivals). Daily mean arrival rates were swept across \num{RGNLEV} provisioning multiples of the simulator's all-miss rate (\num{RGLMISS300} and \num{RGLMISS956} sessions/s; warm-cache from-empty edges $C_{\mathrm{on}}=\num{RGCON300}\times$ at 300k and $\num{RGCON956}\times$ at 955,757 tokens) after \num{RGWARM}\,s of unscored warm-up (\num{RGNCELL} runs/cell: \num{RGOFFS} day offsets $\times$ \num{RGSEEDS} seeds; \num{RGNDONE} completed runs of \num{RGNPLAN} planned, \num{RGNINF} thinned-arm runs skipped where thinning probability exceeded $1$, zero errors). The offline summary check covers 324 cells. It omits the 36 high-volume BurstGPT subset rows that require filtering by trace day.

\begin{figure*}[t]
\centering
\includegraphics[width=\textwidth]{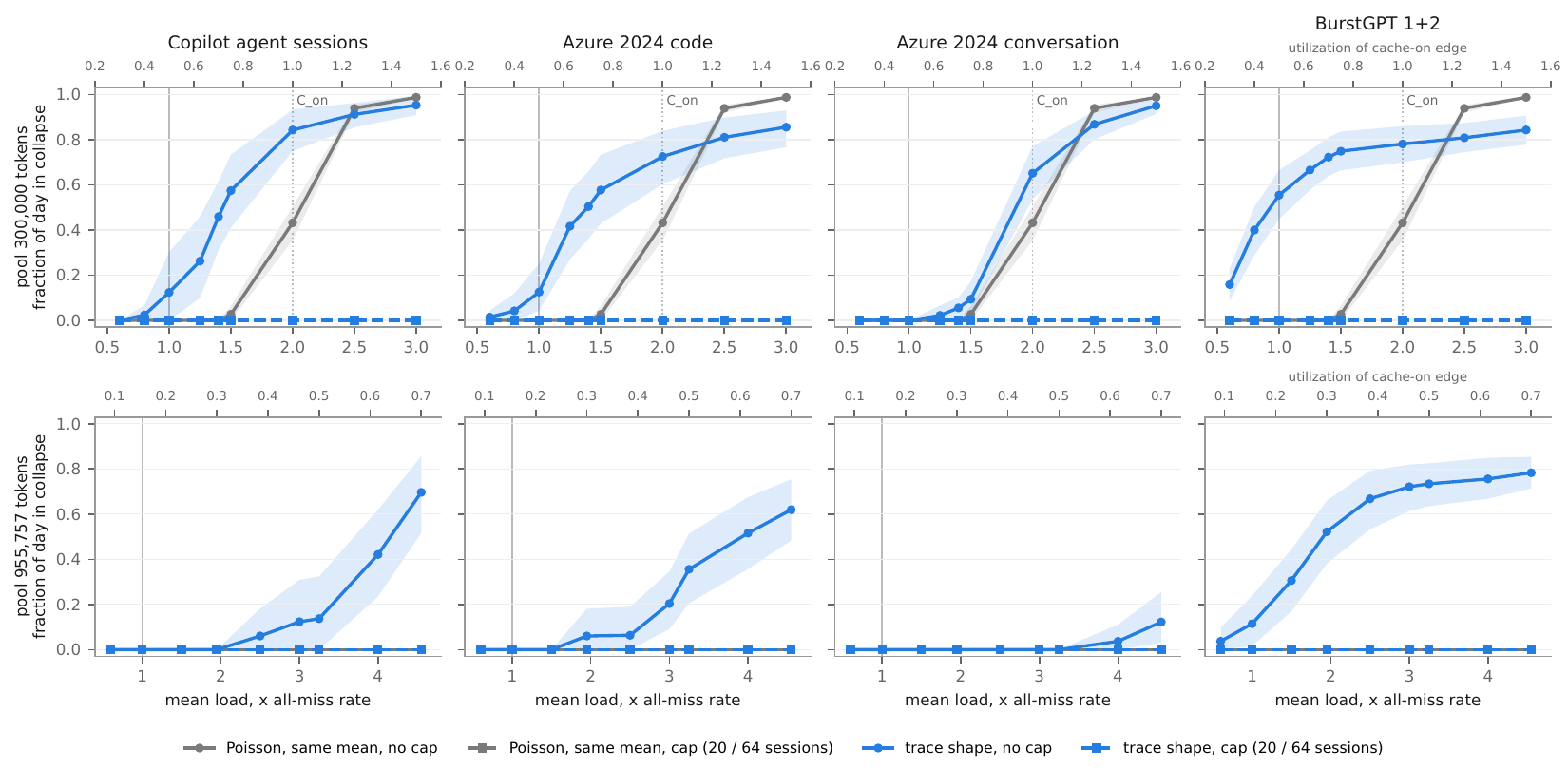}
\caption{Diurnal arrival-trace evaluation on the calibrated discrete-event simulator across four public LLM service traces: mean fraction of the simulated 24\,h day spent in cache-miss collapse versus daily mean load (bottom axis: multiples of simulator all-miss rate; top axis: utilization of warm-cache capacity $C_{\mathrm{on}}$), with 95\% bootstrap bands across day offsets at 300,000-token (top) and 955,757-token (bottom) KV pools. Solid blue: diurnal trace shape; solid grey: stationary Poisson control at equal daily mean; dashed: lossless session cap (\num{RGCAP300} at 300k, \num{RGCAP956} at 955,757, all at $0.00$).}\label{fig:regime}
\end{figure*}

Figure~\ref{fig:regime} and Table~\ref{tab:regime-trap} summarize the fraction of each simulated 24\,h day spent trapped (trailing \num{RGSPAN}\,s follow-up hit share $<\num{RGHITTH}$). Provisioned at \num{RGHRPCT} of warm capacity (30\% headroom: $\num{RGHR300}\times$ all-miss at 300k, $\num{RGHR956}\times$ at 955,757 tokens), stationary Poisson arrivals at the same daily mean spent \num{RGPOIPCT} of the day trapped at 300k (\num{RGPOIANY} runs hitting any trapped window) and $0.00$ at 955,757 tokens. Under real diurnal traffic shapes at the identical daily mean load, the simulated server spent \num{RGRANGE300PCT} of the day trapped at 300k and \num{RGRANGE956PCT} at 955,757 tokens: specifically \num{RGAGTPCT} (95\% bootstrap CI \num{RGAGTCI}; \num{RGAGTANY} of runs trapped, with 0 of \num{RGAGTEPI} episodes recovering before day end) at 300k and a \num{RGAGT956} fraction at 955,757 tokens on the coding-agent trace. Hourly smoothing (\num{RGHOURW}\,s) reproduced the coding-agent trace across all \num{RGHOURLYN} pool-level cells (e.g., difference \num{RGHOURLY} at $\num{RGHR300}\times$ / 300k), consistent with an effect of the diurnal peak hour crossing $C_{\mathrm{on}}$ (median peak hour $\num{RGPEAKP50}\times$ all-miss on \num{RGPEAKDAYS} days). Across traces (i) to (iii) and Poisson controls, zero runs whose peak-hour rate stayed below $\num{RGPKTH}\,C_{\mathrm{on}}$ entered the trap (\num{RGB79} trapped for peak hour in $[0.7,0.9)\,C_{\mathrm{on}}$, \num{RGB911} in $[0.9,1.1)\,C_{\mathrm{on}}$, and \num{RGB11UP} above $1.1\,C_{\mathrm{on}}$). Enabling the static lossless session cap (\num{RGCAP300} at 300k, \num{RGCAP956} at 955,757 tokens) eliminated trapped windows in every run (0 of \num{RGNCAP} capped runs across all traces and pools), at a median per-run mean admission wait of \num{RGCAPWAIT} (p90 \num{RGCAPWAIT90}) on the coding-agent trace at $\num{RGHR300}\times$ / 300k (rising to \num{RGCAPWAITMAX} on the burstiest overloaded API cells where offered load exceeds $\mu(\num{RGCAP300})={}$\num{RGMU20}${\times}$ all-miss). Because this study runs in a single-instance calibrated simulator without autoscaling or client backoff, it characterizes how diurnal peak-to-mean ratios interact with prefix-cache reuse in the model rather than predicting collapse rates of live production deployments.

\begin{table*}[t]
\caption{Calibrated simulator diurnal-trace evaluation: mean fraction of the simulated day in cache-miss collapse without a cap [95\% bootstrap CI] (share of runs hitting any collapsed window), over \num{RGNCELL} runs/cell (\num{RGNBGK} in the last column, BurstGPT days with $\ge\num{RGBGKMIN}$ arrivals). Under the static session cap (\num{RGCAP300} at 300k, \num{RGCAP956} at 955,757), collapsed fraction was $0.00$ across all \num{RGNCAP} capped runs.}\label{tab:regime-trap}
\centering\scriptsize\setlength{\tabcolsep}{2.5pt}
\begin{tabular}{@{}rrllllll@{}}
\toprule
Level & Util. & Poisson & (i) Coding agent & (ii) Azure code & (iii) Azure conv. & (iv) BurstGPT & (iv) Days $\ge$\,\num{RGBGKMIN} \\
\midrule
\multicolumn{8}{@{}l}{\emph{Pool 300,000 tokens (cap \num{RGCAP300} eliminates all trapped windows)}}\\
\num{RGLV300L060} & \num{RGU300L060} & \num{RGF300L060POI} & \num{RGF300L060AGT} & \num{RGF300L060AZC} & \num{RGF300L060AZV} & \num{RGF300L060BGT} & \num{RGF300L060BGK}\\
\num{RGLV300L100} & \num{RGU300L100} & \num{RGF300L100POI} & \num{RGF300L100AGT} & \num{RGF300L100AZC} & \num{RGF300L100AZV} & \num{RGF300L100BGT} & \num{RGF300L100BGK}\\
\num{RGLV300L140} & \num{RGU300L140} & \num{RGF300L140POI} & \num{RGF300L140AGT} & \num{RGF300L140AZC} & \num{RGF300L140AZV} & \num{RGF300L140BGT} & \num{RGF300L140BGK}\\
\num{RGLV300L150} & \num{RGU300L150} & \num{RGF300L150POI} & \num{RGF300L150AGT} & \num{RGF300L150AZC} & \num{RGF300L150AZV} & \num{RGF300L150BGT} & \num{RGF300L150BGK}\\
\num{RGLV300L200} & \num{RGU300L200} & \num{RGF300L200POI} & \num{RGF300L200AGT} & \num{RGF300L200AZC} & \num{RGF300L200AZV} & \num{RGF300L200BGT} & \num{RGF300L200BGK}\\
\num{RGLV300L300} & \num{RGU300L300} & \num{RGF300L300POI} & \num{RGF300L300AGT} & \num{RGF300L300AZC} & \num{RGF300L300AZV} & \num{RGF300L300BGT} & \num{RGF300L300BGK}\\
\midrule
\multicolumn{8}{@{}l}{\emph{Pool 955,757 tokens (cap \num{RGCAP956} eliminates all trapped windows)}}\\
\num{RGLV956L100} & \num{RGU956L100} & \num{RGF956L100POI} & \num{RGF956L100AGT} & \num{RGF956L100AZC} & \num{RGF956L100AZV} & \num{RGF956L100BGT} & \num{RGF956L100BGK}\\
\num{RGLV956L195} & \num{RGU956L195} & \num{RGF956L195POI} & \num{RGF956L195AGT} & \num{RGF956L195AZC} & \num{RGF956L195AZV} & \num{RGF956L195BGT} & \num{RGF956L195BGK}\\
\num{RGLV956L325} & \num{RGU956L325} & \num{RGF956L325POI} & \num{RGF956L325AGT} & \num{RGF956L325AZC} & \num{RGF956L325AZV} & \num{RGF956L325BGT} & \num{RGF956L325BGK}\\
\num{RGLV956L400} & \num{RGU956L400} & \num{RGF956L400POI} & \num{RGF956L400AGT} & \num{RGF956L400AZC} & \num{RGF956L400AZV} & \num{RGF956L400BGT} & \num{RGF956L400BGK}\\
\num{RGLV956L455} & \num{RGU956L455} & \num{RGF956L455POI} & \num{RGF956L455AGT} & \num{RGF956L455AZC} & \num{RGF956L455AZV} & \num{RGF956L455BGT} & \num{RGF956L455BGK}\\
\bottomrule
\end{tabular}
\end{table*}

\subsection{Scope of the evidence}\label{app:limits}\label{app:limitsfull}\label{app:further}

Table~\ref{tab:claims} summarizes the results of the paper with the evidence and scope of each.
\input{sections/tab_claims}

\paragraph{Consolidated technical scope boundaries.} Complementing Sec.~\ref{sec:limits}, twelve concrete boundary conditions govern interpretation of our theoretical and empirical results:
(1)~\emph{Workload structure:} Synthetic benchmarks use Poisson arrivals, uniform token IDs, fixed greedy decode lengths (lognormal on shared prefix), and exponential tool times; SWE-bench Verified replays preserve recorded turn/token/tool structure across \num{TRTSESS} trajectories (\num{TRTSHORT} truncated, \num{TRTSHORTPCT}) from one agent scaffold without latency-adaptive client backoff.
(2)~\emph{Model and hardware matrix:} Single-GPU benchmarks cover 7B to 9B dense models across A100, H200, and 48\,GB A40 GPUs, complemented by four-GPU TP4 Qwen2.5-32B and a four-replica A100 fleet (host-DRAM KV offloading and disaggregated prefill-decode tiers are not tested).
(3)~\emph{Scheduling policies:} Theorems assume FCFS admission without waiting-queue refresh; SGLang's LPM scheduler was evaluated at $\num{SEEDSRATE}\,\lref$ where waiting queues exceeded its \num{LPMTTHRESH}-request FCFS fallback threshold.
(4)~\emph{Observation horizons and queue growth.} We observe collapse over 8,700\,s to 12\,h. In the last 3,000\,s of initial single-GPU, fresh-seed and 32B burst runs, respectively, backlog slopes were positive in 28 of 30, 10 of 10 and 8 of 8. Regressing the 10\,s bin means of sessions in the system on time, slopes exceeded half the excess arrival rate over \lref{} in \num{CLSLOPEHELD} initial runs (\num{CLSLOPELLAMA} on Llama-3.1-8B at $\num{CLSLOPELLAMARATE}\,\lref$), \num{SEEDSCALLED} fresh runs and \num{CELLBTRAPN} of \num{CELLBBURSTN} 32B runs.
(5)~\emph{Replication granularity:} Most cells use 3 to 10 shared seeds (exact Clopper-Pearson intervals reported where $N\ge4$), while the fleet controls \texttt{N}, \texttt{G} and \texttt{LO} each have one seed. We report hardware and fleet studies separately.
(6)~\emph{Model-engine abstractions:} Engines share pages/blocks by prefix content, evict from context tails during decode, and (on vLLM) preempt active requests; measured throughput varied little between the two queue depths at 300,000 tokens on the A100 (fine-cut boundary \num{FINEL4CI}\,\lref); on the A40 at 300,000 tokens flatness was not established and the boundary \num{T5AFIRTHCI}\,\lref{} lies about $0.04\,\lref$ above the measured deep-queue throughput; both are unresolved at SGLang's native pool and on the A40 at 200,000 tokens; and in unrecovered default runs the fitted slope of backlog drift versus load is \num{FINEK1R} of the slope that a fixed service rate implies (deepest-cut hit-return timing matched fluid estimates in \num{CLDEEPCUTHELD} runs).
(7)~\emph{Asymptotic threshold theorem:} Theorem~\ref{thm:threshold} does not cover exact criticality $\lambda=\lambda_c$, or finite collapse/drain time bounds under general service and tool-time laws (post-cut time to first hit under exponential tool times, turn-count blindness, and conditional geometric cut turns is analyzed in App.~\ref{RCV:sec}), and requires $\poolM\ge\Emax$ (\clause{THM1POOL}).
(8)~\emph{Burst-free persistence bounds:} Appendix~\ref{SH:sec} bounds time to first needed-entry eviction or blocked send on a unit-rate server (shifted from empty start by factor \num{LIFE3PI0} at $2.5\,\lref$) rather than full transition time to collapse.
(9)~\emph{Cap certificates:}\label{app:pgate} Theorem~\ref{thm:capmain} proves weak queue-emptying recurrence under exponential tool times and turn-indexed sizes; cap \num{T3SAN956} destabilizes above \lref{} when mean tool time exceeds \num{CNZBAR12}\,s, static closed-loop cap \num{CAPSTD} at 300,000 tokens is certified only up to $\num{CNNOFIT20}\,\lref$, and at $\num{CRSRATE}\,\lref$ cap $n^*=\num{CSNSTAR300}$ passed the finite-window slope test in \num{CRSCAP7KEEP} A100 vs.\ \num{CR2NSKEEP} A40 runs (an exploratory native-pool token-ledger gate also prevented collapse at one rate above its proved emptying bound).
(10)~\emph{Goodput and waiting cost:} Lossless capping queued \num{OPWAITCAPPED} of arrivals across paired burst tests (\num{TRTWAIT} on replay, median \num{TRTWAITMED}), trailing shedding and parking on goodput and trailing \num{BSTAGAINSTFR} (\num{BS135AGAINSTFR}) policies on p95 first-reply latency at $\num{BSTRATE}$ ($\num{BS135RATE}\,\lref$).
(11)~\emph{Rescue scope beyond pool-sized caps:} Proposition~\ref{appS:prop-rescue} certifies mid-overload pausing recovery and auto-release under processor sharing below $\lambda_B(n)$, leaving closed-loop caps above $\hat n_\poolM$ (such as cap \num{CAPSTD} at 300,000 tokens) and token-budget parking/headroom rescue without sufficient stability theorems.
(12)~\emph{Multi-replica scope:} Empirical fleet routing uses a client-side router over four homogeneous replicas without cross-session shared prefixes, and mixed-traffic cap \num{FLTNCAP} lies outside Theorem~\ref{FT:thm-pooled}.

\subsection{Comparison with recent serving studies}\label{app:relatedlong}

\paragraph{How a queue loses reuse.}
\citet{lu2026cachetrap} characterize vulnerability to a finite surge in disaggregated serving. Their fluid departure curve has a stable and an unstable equilibrium over a range of arrival rates. They also vary continuing arrivals from a fixed post-surge state and evaluate Basin on H200s. Theorem~\ref{thm:threshold} asks a different question about a single greedy queue. Starting from any finite state, can random arrivals alone make every future follow-up miss? We derive the hit process from FCFS order and LRU eviction of private contexts. The engine experiments do not evaluate Basin or test a disaggregated deployment.

\paragraph{What counts as recovery.}
\citet{huang2026bursts} find degradation only in the burst arm of nine of twelve matched 8B pairs and in both arms of two more. Their workload balance gives a necessary drain condition under all misses. Their two-hour bracket of \num{HLBRKLO} to \num{HLBRKHI} times the cache-disabled rate concerns remaining cold work. We estimate backlog drift and count returning hits separately (App.~\ref{app:cuts}). On their seven matched 8B seeds with collapse across controls, between-turn parking restored service in seven cases and an entry-only cap in \num{HLCAPREC}. Our experiments distinguish prevention from an empty start, pausing after collapse, and the cost of waiting outside the engine.

\paragraph{Admission and routing.}
\citet{he2026robotfleets} evaluates static and adaptive caps with a fixed population of robots. Our gate receives open-loop arrivals, so aggregate tool time limits its throughput even when every follow-up hits. \citet{dai2026salt} compare queueing and first-turn rejection using exogenous session lifetimes. They bound expected backlog for queueing and rejection probability after overload for a loss system. Their SALT controller estimates KV footprints online. We compare count-based and latency-based shedding with lossless controls under a common deadline, without their footprint estimator. \citet{miao2026park} jointly optimize admission, routing and retention. Their PARK controller is distinct from the between-turn budgeter in Table~\ref{appI:tab-base}. Our fleet comparison holds the escape thresholds fixed and varies the per-replica cap, which affects both entry and migration.

\paragraph{Other sources of shared GPU load.}
Other serving systems jointly manage workflow execution, placement and eviction~\citep{ling2026core,malvankar2026residency,hong2026contexture,ravi2026aggron,wang2026mars}. KVFlow uses execution graphs to prioritize eviction and prefetching across agents~\citep{pan2026kvflow}. PACE regulates parallel branches within a request to limit latency imposed on other requests in the batch~\citep{gandhi2026pacing}. Our model follows independent sessions across tool calls, with one outstanding request per session and no shared execution graph.
\FloatBarrier

%% file: floats/fig_boundary_full.tex
\begin{figure}[t]
  \centering
  \includegraphics[width=\columnwidth]{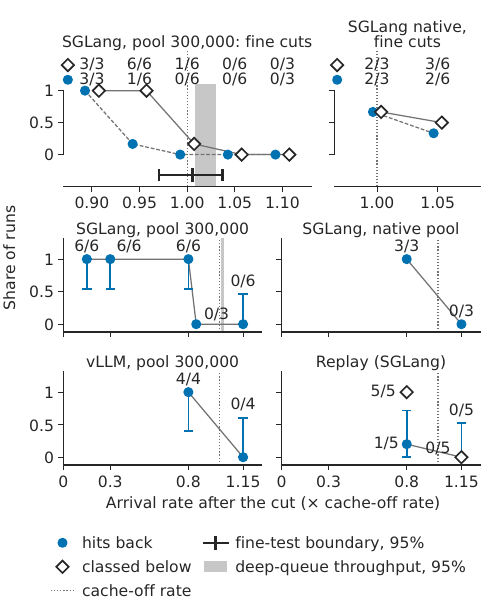}
  \caption{Complete post-burst rate-cut breakdown across engines, pools, and workloads (expanding Fig.~\ref{fig:boundary}). Top row: fine 12\,h cuts at the 300,000-token and native pools (annotations above each tick report runs classed below followed by runs restoring hits). Lower panels: coarse cuts per setup. Filled circles plot the fraction restoring hits (with 95\% Clopper-Pearson intervals where $N\ge4$); open diamonds plot the fraction classed below (hits returned or the backlog fell). Dotted line: \lref; horizontal bar under the 300,000-token panel: fitted boundary $\num{FINEL4C}\,\lref$ (\num{FINEL4CI}); grey band: deep-queue throughput $\hat\mu_*\lref$ (\num{SATXSTARCI}).}\label{fig:boundaryfull}
\end{figure}

%% file: sections/tab_claims.tex
\begin{table*}[t]
\caption{Summary of the theoretical and empirical results (scope in Sec.~\ref{sec:limits} and below). Empirical counts report $k$ of $N$ replications; arrival rates are multiples of \lref.}
\label{tab:claims}\label{tab:results}
\centering\small
\setlength{\tabcolsep}{4pt}\renewcommand{\arraystretch}{0.98}
\begin{tabular}{@{}>{\raggedright\arraybackslash}p{5.3cm} >{\raggedright\arraybackslash}p{6.3cm} >{\raggedright\arraybackslash}p{4.9cm}@{}}
\toprule
Result (type; section) & Evidence or theorem & Scope\\
\midrule
Tested bursts caused persistent hit loss and longer sessions (empirical; \ref{sec:twostates}) &
Collapsed in \num{CLBURSTTRAP} five-setup runs (\num{CLNOBURSTHIT} baselines healthy), \num{T1A40B1} on A40, and with the burst spread over 10 or 30\,min (\num{SNOVAB10}, \num{T1A40B10}; App.~\ref{app:collapse}); lower bounds of \num{SC-RLLO} to \num{SC-RLHI} times the capped median in nine pairs with finite medians (Table~\ref{tab:outcomes}; App.~\ref{app:cost}) &
Observed to run end (8,700\,s to 12\,h); on Llama-3.1-8B at $\num{CLSLOPELLAMARATE}\,\lref$, the slope exceeded the growth threshold in \num{CLSLOPELLAMA} runs\\
Under FCFS and LRU eviction, prefix hits cannot shift stability threshold $\lambda_c=\mustar\lmiss$ (theory; \ref{sec:model}) &
Theorem~\ref{thm:threshold} (proved in App.~\ref{app:model}) &
Asymptotic (no onset-time bound); under preemption, part~(ii) holds for first admissions in keep mode without modeling decode memory growth (App.~\ref{PE:sec})\\
Backlog drift changes near \lref{} at the default pool. Model time to first hit is $V_\psi(0)/(1-\rho)$ to first order (empirical \& theory; \ref{sec:wheredrain}, App.~\ref{RCV:sec}) &
Hits restored in all synthetic SGLang cuts $\le0.80\,\lref$ (\num{CLCUT85HITS} at $0.85$ in 8,700\,s), \num{VCUTDRAIN} on vLLM, \num{TRTCUT80HITS} on replay; nominal 95\% interval for the crossover $\num{FINEL4CI}\,\lref$ vs.\ $\hat\mu_*=\num{SATXSTAR}$ (Fig.~\ref{fig:boundary}); first-hit time Thms.~\ref{RCV:thm-R} and~\ref{RCV:thm-R2}, Cor.~\ref{RCV:cor-B} (App.~\ref{RCV:sec}) &
Localized at 300k tokens (native and A40 200k unresolved); slope vs.\ load is \num{FINEK1R}$\times$ all-miss; the first-hit bounds assume a turn-blind rule and conditional geometric cut turns\\
In burst tests, controls limiting concurrency preserved hits and pausing caps restored them (empirical; \ref{sec:remedies}) &
High-hit regime kept in \num{CLCAPHIT} burst runs (\num{BSTPREVOTHER} other controls, shedding at $n$ included, Table~\ref{tab:base}); mid-overload recovery in \num{CLRESCUEREC} and \num{SEEDSRESCUEGOOD} A100 runs, \num{RR135K} and \num{RR200K} on A40, and \num{T8RESCK} on TP4 32B &
Trades rejections for gate queuing; shedding, latency shedding, parking and headroom all finished more sessions on time than the cap, on average, at $\num{BSTRATE}$ and $\num{BS135RATE}\,\lref$\\
A permanent pool-sized cap protects reuse. Gate recurrence also depends on tool waits (theory; \ref{sec:cap}) &
Theorems~\ref{thm:capmain} and~\ref{GB:thm}, Proposition~\ref{appS:prop-rescue}, Table~\ref{tab:capcert} (proved in App.~\ref{app:lossless}) &
Auto-release can allow later collapse. At $n^*=\num{CSNSTAR300}$, \num{CRSCAP7KEEP} A100 and \num{CR2NSKEEP} A40 runs passed the finite gate-slope test\\
Capped escape avoided a cascade under a targeted burst. The pooled model uses no migration (empirical \& theory; \ref{sec:remedies}, \ref{sec:cap}) &
Escape with and without cap \num{FLTNCAP} on the same \num{FLTD-NARR} base arrivals. Median time from arrival was \num{FLTC-EC4-TALL} and \num{FLTC-E4-TALL}\,s, respectively (App.~\ref{app:fleet}). See Theorems~\ref{FT:thm-uncapped} to~\ref{FT:thm-pooled} for the model &
Four homogeneous A100 replicas without shared prefixes; the model result for skew concerns load-oblivious routing (escape and cap \num{FLTNCAP} lie outside)\\
\bottomrule
\end{tabular}
\end{table*}

%% file: sections/lean/appA.tex
\providecommand{\supp}[1]{\ref*{S-#1}}
\providecommand{\twin}[1]{}
\providecommand{\twinproved}[1]{}

\section{The queueing model and Theorem~1}\label{app:model}
This appendix states \modelK{} and every hypothesis (App.~\ref{A:sec-model}), Theorem~\ref{thm:threshold} in full
with its general form, Theorem~$1'$, and a map of its proof (Table~\ref{A:tab-map}, App.~\ref{A:sec-arch}), and the
hypotheses' status on the engines (App.~\ref{app:hypotheses}). All supporting lemmas and extensions cited below are proved within these appendices. This
appendix proves every clause of
Theorem~\ref{thm:threshold}: (i)(a) to (e), the lower side (App.~\ref{A:sub-A5} and~\ref{A:sub-A6}); the trap of (ii)(a), by the miss certificate (App.~\ref{A:sec-hitrule})
and the coupling, the exit bound and the trap (App.~\ref{A:sub-trap}); the linear growth of (ii)(b)
(Corollary~\ref{A:UI-St3}, with Lemma~\ref{A:FM-LemO}); the conditional bound of (ii)(c) (Proposition~\ref{A:UI-St4},
with Remarks~\ref{A:UI-RemEinf} and~\ref{A:UI-RemL}); and (ii)(d), free mode (App.~\ref{FM:sec}: Theorem~\ref{FM:thm},
Corollary~\ref{FM:cor}, Proposition~\ref{FM:prop-c}, the weaker bound that holds, and Proposition~\ref{FM:prop-cx}, an
instance in which (ii)(c) fails). App.~\ref{PE:sec} adds preemption to the model. This appendix also proves every lemma these proofs use: the routine steps of the construction (Remark~\ref{A:G0},
Lemmas~\ref{A:T1-TruncAdm}, \ref{A:ST-N} and~\ref{A:T1-PathMeas}), the change of units (Lemma~\ref{A:UI-Lem0p}), the
truncation (Lemma~\ref{A:UI-LemT}), the finite replacement of the construction (Lemma~\ref{A:T1-LemG}), a start time
(Lemma~\ref{A:FM-LemS}), the independence of the construction's data at a deterministic time
(Lemma~\ref{A:LF-Lem6}), and Poisson arrivals after a stopping time (Lemma~\ref{A:ST-A0p}). This appendix reports no measured value:
every number in it is a constant of \modelK{} or a value of such a constant for a constructed server. The constants of Theorem~\ref{thm:threshold}\,(i) are written $\cemp$ (the empty
fraction) and $\chit$ (the hit rate).

\subsection{The model and its hypotheses}\label{A:sec-model}\label{A:sub-A1}
This sub-section states \modelK{} in full (Definition~\ref{A:modelK}; Definition~\ref{def:modelK} is a short form of it),
the server's work and rate rule, every hypothesis on the server, each named once, where every other hypothesis is
defined, the derived quantities, and the constants of the lower side. The hypotheses \textsc{Model}, \textsc{Greedy} and \textsc{Speed} of Theorem~\ref{thm:threshold} correspond to the
ones below as Corollary~\ref{A:TH1-CorS} states; the size bounds that this appendix calls (H1) and (H2) are the bounds on
reservations and entries in Definition~\ref{def:modelK}.

\paragraph{Sessions, requests and events.}
A session $j$ has $T_j\in\{1,\dots,K\}$ turns, $K<\infty$. Turn $k$ of $j$ is the request $q=(j,k)$. It has two sizes in
tokens: its \emph{reservation} $e_q$ (what $q$ holds while it runs: prompt plus reserved completion) and its \emph{item}
$x_q$ (the cache entry the session holds after the turn: prompt plus realized completion). A \emph{follow-up} is a
turn $k\ge2$; the \emph{own size} of the follow-up $(j,k+1)$ is $s=x_{j,k}$, the item left by the previous turn. Sizes
are driving data: $x_q$ is defined for every request, also while $q$ runs. Turn~1 of $j$ is sent at $j$'s arrival.
Request $(j,k)$ is sent at $S_{j,k}$, admitted at $A_{j,k}\ge S_{j,k}$ and completed at $L_{j,k}>A_{j,k}$
($L_{j,k}=+\infty$ if the turn does not exist or never completes). If $k<T_j$, turn $k+1$ is sent at
$S_{j,k+1}=L_{j,k}+Z_{j,k}$, with a \emph{tool time} $Z_{j,k}\ge0$. A session is \emph{present} from its arrival until
$L_{j,T_j}$. It is \emph{in a tool call} at $t$ if $L_{j,k}\le t<S_{j,k+1}$ for some $k$; otherwise a present session
has one \emph{outstanding} request (sent, not completed), which is \emph{waiting} (not admitted) or \emph{running}
(admitted, not completed). A session has at most one outstanding request. All arrivals, sends, admissions, completions
and evictions are totally ordered, by time and, at equal times, by the fixed rule of item~\ref{A:modelK-con} below;
``before'' always means earlier in this order. An \emph{event state} is the state between two consecutive events; the
event state between events at times $t_n\le t_{n+1}$ is \emph{current} at every $t\in[t_n,t_{n+1}]$. The queue order
$\prec$ on requests is the order of their sends.

\begin{definition}[\ModelK{} in full\twin{A:modelK}]\label{A:modelK}
\ModelK{} with tool times of finite mean, hypothesis (K$_{\rm fm}$), consists of the following items.
\begin{enumerate}[label=\arabic*., ref=\arabic*, leftmargin=*, itemsep=1pt]
\item\label{A:modelK-arr} \emph{Arrivals.} Fresh sessions arrive at the epochs of a Poisson process of rate
$\lambda>0$. In addition there are $B<\infty$ burst sessions at deterministic times, the last at $t_B$ ($t_B=0$ if
$B=0$), and the sessions of a finite initial state (item~\ref{A:modelK-init}). Every session carries a label fixed in
advance: the initial sessions $\iota_1,\dots,\iota_{n(0)}$, the burst sessions $b_1,\dots,b_B$, and the fresh sessions
$m=1,2,\dots$ in arrival order.
\item\label{A:modelK-turns} \emph{Turn counts.} The fresh turn counts $T_m$ are i.i.d., bounded by $K<\infty$, with
$G_k=P(T\ge k)$, and independent of the arrival times. The turn counts and size vectors of the burst and initial
sessions are given.
\item\label{A:modelK-tool} \emph{Tool times.} If $k<T_j$, turn $k+1$ of $j$ is sent $Z_{j,k}$ after turn $k$ completes.
Write $\mathcal C$ for the countable set of tool-call indices $c=(j,k)$, $j$ a label and $1\le k\le K$, and
$\mathcal C_0\subset\mathcal C$ for the finite set of \emph{initial tool calls}: the tool call $(j,k_0)$ in which an
initial session is at time~0, whose residual tool time is $Z_{j,k_0}$. There is a law $P_Z$ on $[0,\infty)$ with
mean $\bar z=EZ<\infty$. For every $c\in\mathcal C\setminus\mathcal C_0$, $Z_c$ has law $P_Z$; these $Z_c$ are
independent of each other and of the vector $(Z_c)_{c\in\mathcal C_0}$ of initial residuals, which has any law on
$[0,\infty)^{\mathcal C_0}$ (so the initial residuals are finite almost surely).
\item\label{A:modelK-ind} \emph{Independence} (P5). Five families are mutually independent: the Poisson epochs; the turn
counts (fresh, burst and initial); the size vectors of all sessions (any joint law obeying the size bounds (H1), (H2)
of item~\ref{A:modelK-sizes}); the tool times
of all labels and all $k\le K$, initial residuals included, as one family; and the server's randomness $U$, a random
element. The filtration $(\mathcal F_t)$ is generated by the arrival epochs $\le t$, the turn counts and size vectors
of the sessions arrived by $t$ (the initial ones at time~0), $U$ and the path up to $t$, and it is completed by the
$P$-null sets.
\item\label{A:modelK-sizes} \emph{Sizes.} The size vector of a session $j$ has $K$ entries $(e_{j,k},x_{j,k})_{k\le K}$,
of which turn $k\le T_j$ uses the $k$-th. (H1) $0<e_{\min}\le e_{j,1}\le\dots\le e_{j,K}\le\Emax\le\poolM$:
reservations do not shrink within a session, and every reservation fits the pool. (H2) $0<x_{\min}\le x_{j,k}\le
e_{j,k}$ for $k\le K$.
\item\label{A:modelK-item} \emph{One whole-context item per session.} At every event state the pool holds the
reservations of the running requests and at most one idle item per session, with the \emph{pool invariant}
\[\textstyle\sum_{q\ \mathrm{running}}e_q+\sum_{\mathrm{idle\ items}}x\le\poolM.\qquad\text{(Inv)}\]
An item is inserted, idle, when its request completes; its \emph{recency} is its insertion event. In \emph{keep} mode
the item of a final turn $(j,T_j)$ is inserted like any other item; in \emph{free} mode it is not inserted. A follow-up
hits if and only if its own session's item is resident at its admission; there are no partial matches. Turn~1 always
misses.
\item\label{A:modelK-fcfs} \emph{FCFS admission without skipping.} Only the waiting request first in $\prec$ (the
\emph{head}) may be admitted, at an instant at which $\sum_{\rm running}e+e_{\rm head}\le\poolM$. A further admission
constraint (a cap on running requests, a token budget) may delay the head; no other request is admitted while it waits.
\item\label{A:modelK-lru} \emph{LRU eviction on demand, no refresh.} At the admission of a follow-up $(j,k+1)$: first, if
$j$'s item is resident, it is removed from the idle set and the request \emph{hits}; otherwise it \emph{misses}. Then
idle items are evicted in increasing recency until (Inv) holds with the new reservation added. An idle item leaves the
pool only by such an eviction or at its own session's next admission; idle items are not refreshed.
\item\label{A:modelK-con} \emph{The server and the construction.} Let $\mathcal E_n$ be the history after the $n$-th
event: the first $n$ events (time, kind, session, request, hit decision, evicted items) and the data revealed at them,
namely at an arrival the session's turn count and size vector, and at the send of turn $k+1$ the tool time $Z_{j,k}$
that has just ended; the initial state is revealed as event~0 at time~0. After the $n$-th event, at time $t_n$, the
server fixes, as a measurable function of $(\mathcal E_n,U)$ defined on every history, a \emph{candidate} next
endogenous event (an admission, with its hit decision and evictions, or a completion) obeying the rules above, at a
time $\tau_{n+1}\in[t_n,\infty]$; a candidate completion is computed from the rates, by the work rule (C) and
the rule of non-anticipating rates (R) below. The
$(n+1)$-th event is the earliest of: the candidate; the next arrival (fresh or burst); and the next end
$L_{j,k}+Z_{j,k}$ of a tool call in progress (a send). Objects at equal times are ordered by a fixed strict total order
(by kind and label), and the next event is the first of the earliest objects in this order. If the $(n+1)$-th event is
not the candidate, the candidate is discarded and the server fixes a new one after the new event.
\item\label{A:modelK-init} \emph{Finite initial state} (IS). Finitely many sessions, each waiting, running (possibly
partly served), in a tool call (its residual tool time is its $Z$, item~\ref{A:modelK-tool}) or ended with an idle item;
(Inv) holds in it; each session holds at most one idle item, and a session with a running request holds none; the
waiting requests carry their order $\prec$, and they and the running requests precede in $\prec$ every later send; a running request has its work, $c^h_k$ (hit) or
$c^m_k$ (miss), already fixed and owes at most that work; the idle items carry a given recency order, all before
time~0. The initial state is deterministic.
\end{enumerate}
Hypothesis (K) is the case $P_Z=\mathrm{Exp}(\bar z)$, $\bar z\in(0,\infty)$, with i.i.d.\ $\mathrm{Exp}(\bar z)$
initial residuals (exponential tool times).
\end{definition}

The process built by item~\ref{A:modelK-con} is $X$. $X(u)$ is the event state after all events at times $\le u$, and
``at $u$'' means in $X(u)$. The map $u\mapsto X(u)$ is right-continuous and piecewise constant, with locally finitely
many jumps almost surely (Lemma~\ref{A:LL-FactLF}). \emph{Null sets.} Every filtration used here is completed by the
$P$-null sets. A set defined by a pathwise statement that holds on locally finite paths, which equals a set in
$\mathcal F_t$ up to the null set of paths that are not locally finite, is then itself in $\mathcal F_t$; this makes
the hitting times of $u\mapsto X(u)$ used below stopping times.

\paragraph{Work and rates.}
\begin{description}[leftmargin=0pt, itemsep=1pt, font=\normalfont\bfseries]
\item[(C)] \emph{Work rule.} An admitted request $q=(j,k)$ has work $w_q=c^h_k$ on a hit and $w_q=c^m_k$ on a miss, with
$0<c^h_k\le c^m_k$ and $c^h_1=c^m_1$. It receives service at rate $\sigma_q(t)\ge0$ while it runs and $\sigma_q(t)=0$
while it does not, and it completes when its received service reaches $w_q$. So every admitted request has work at least
$c_{\min}=\min_kc^h_k$.
\item[(R)] \emph{Non-anticipating rates.} After the $n$-th event, at time $t_n$, the rates on $[t_n,t_{n+1})$ are a
measurable, non-negative function of $(\mathcal E_n,U,t-t_n)$, defined on every history.
\item[(R$_{\rm loc}$)] (R), and the rule is locally integrable on every history:
$\int_{t_n}^{t_n+r}\sigma_q<\infty$ for every $r<\infty$. Under the upper bound (Hi) below, the truncated rule
$\sigma'_q=\sigma_q\min(1,\muhi/\sigma)$ is bounded on every history and builds the same process
(Remark~\ref{A:rem-sigmaprime}), so (R) and (Hi) give (R$_{\rm loc}$) for $\sigma'$.
\end{description}
The \emph{total rate} is $\sigma(t)=\sum_q\sigma_q(t)$; a hit's progress is counted at its hit cost. The
\emph{miss-valued rate} is $\sigmam(t)=\sum_{q\ \rm running}\sigma_q(t)\,c^m_{k(q)}/w_q$: a unit of service to a
request of work $w$ at turn $k$ counts $c^m_k/w$. Since $w_q\le c^m_{k(q)}$, $\sigmam\ge\sigma$, and on a request that
misses the two coincide. The lower side uses a lower bound on $\sigmam$ and no upper bound; the upper side uses an upper
bound on $\sigma$ and no lower bound. Each side's hypothesis is thus in the weaker of the two conventions.

\emph{``At $t$'' and (Path).} After the $n$-th event the rates on $[t_n,t_{n+1})$ are fixed by $\mathcal E_n$. A bound
``at $t$'' refers to the state that governs $t$: the state after the event $n$ with $t_n\le t<t_{n+1}$. When
$t_n<t_{n+1}$ this state is $X(t)$ (every event of index $\le n$ is at a time $\le t_n\le t$, every later one at a time
$\ge t_{n+1}>t$); when $t_n=t_{n+1}$ the interval is empty and no rate is in force. \textbf{(Path)}, bounds on every
path: each bound below, and (I) (the head admitted at once), is required at every such $t$ of every path, for every value of the driving data. This is the reading ``along
the path of $X$''. A server whose bounds hold on every history satisfies (Path).

\paragraph{Hypotheses on the server.}
\begin{description}[leftmargin=0pt, itemsep=1pt, font=\normalfont\bfseries]
\item[(I)] If no request runs and some request waits, the head is admitted at once.
\item[(Sat$^m$-1)] \emph{A lower bound on the miss-valued rate.} There is $\muone>0$ with $\sigmam(t)\ge\muone$ at every $t$ at which some request runs.
\item[(Sat$^m$-b)] \emph{A lower bound on the miss-valued rate with many requests outstanding.} There are an integer $b\ge1$ and $\mub\ge\muone$ with $\sigmam(t)\ge\mub$ at every $t$ at which some
request runs and $\outreq(t)\ge b$.
\item[(Hi)] \emph{The upper bound.} There is $\muhi\in(0,\infty)$ with $\sigma(t)\le\muhi$ at every $t$. (A bound 0 implies every positive bound,
so positivity loses nothing; the upper side divides by $\muhi$.)
\item[(U$_\infty$)] \emph{The upper bound with many requests outstanding.} There are an integer $b'\ge1$ and $\muinf\in(0,\muhi]$ with $\sigma(t)\le\muinf$ at every $t$ at which
$\outreq(t)\ge b'$.
\item[(S$_*$)] \emph{Saturation at $\mustar$.} There is $\mustar\in(0,\infty)$ such that for every $\epsilon>0$ there are
integers $b_\epsilon\ge1$ and $b'_\epsilon\ge1$ with $\sigmam(t)\ge\mustar-\epsilon$ at every $t$ at which some request
runs and $\outreq(t)\ge b_\epsilon$, and $\sigma(t)\le\mustar+\epsilon$ at every $t$ at which $\outreq(t)\ge
b'_\epsilon$.
\end{description}
Lower bounds on the total rate $\sigma$ in place of $\sigmam$ imply (Sat$^m$-1) and (Sat$^m$-b), since $\sigmam\ge\sigma$;
only the miss-valued forms are used.

\paragraph{Where the other hypotheses are defined.} (P5), (H1), (H2), (Inv) and (IS) are items of
Definition~\ref{A:modelK}; the forms used by single steps of the lower side are in App.~\ref{A:sub-A5}; (F1) to (F6) of free mode in
App.~\ref{FM:sec}.

\paragraph{Derived quantities, counts and events.}
$\lmiss=1/\sum_kG_kc^m_k$ (the all-miss capacity) and $\rhoK=\lambda/\lmiss=\lambda E[\sum_{k\le T}c^m_k]$;
$\Wmax=\sum_{k\le K}c^m_k$; $c_{\min}=\min_kc^h_k$; $R_{\max}=\lfloor\poolM/e_{\min}\rfloor$, a bound on the number of
running requests by (Inv) and (H1); $D=E[T-1]\bar z$; $\bar G_>(y)=P(Z>y)$ for $y\ge0$. In $X(u)$, $n(u)$,
$n_{\rm tool}(u)$ and $\outreq(u)=n(u)-n_{\rm tool}(u)$ count the present sessions, those in a tool call, and those with
a request outstanding, which is the number of outstanding requests. The system is \emph{empty} at $u$ if $n(u)=0$ (in
keep mode idle items may remain in the pool). A \emph{busy period} is a maximal interval contained in
$\{u:\text{some request runs at }u\}$; it is \emph{infinite} if it is unbounded above. $\mathrm{Hits}(t)$ counts the
follow-ups admitted in $[0,t]$ with a hit; $\mathrm{Fol}_s(t)$ the follow-ups sent by $t$, a follow-up waiting or
running in the initial state counted as sent; $\mathrm{Fol}_a(t)$ the follow-ups admitted in $[0,t]$. $\lvert\cdot\rvert$
is Lebesgue measure.

\emph{Tool calls.} For $c=(j,k)\in\mathcal C$: if $k<T_j$ and turn $k$ of $j$ completes at an event of the process,
its start is $L_c=L_{j,k}$ and its end $\Gamma_c=L_c+Z_c$; if $c\in\mathcal C_0$, $L_c=0$ and $\Gamma_c=Z_c$; otherwise
$L_c=\Gamma_c=+\infty$. Call $c$ \emph{not ended} at $t$ on $O_c(t)=\{\Gamma_c>t\}$ (this includes ``not started'',
$L_c>t$, and ``never exists'', $L_c=\infty$) and \emph{in progress} at $t$ on $\{L_c\le t<\Gamma_c\}$. On $O_c(t)$ the
\emph{residual} is $R_c(t)=Z_c$ on $\{L_c>t\}$ and $R_c(t)=\Gamma_c-t$ on $\{L_c\le t<\Gamma_c\}$; for a tool call that
starts after $t$, $R_c(t)$ is its whole length. $\sigma_0=\max\{\Gamma_c:c\in\mathcal C_0\}$ ($\sigma_0=0$ if
$\mathcal C_0=\emptyset$) is the end of the last tool call in progress at time~0; it is finite almost surely, because the
initial residuals are finitely many and finite almost surely, and it is a stopping time, because the ends are events of
the path. $N(t)$ is the number of Poisson epochs in $(0,t]$; the fresh label of the $i$-th Poisson arrival after $t$ is
$N(t)+i$. $\Pi_\tau$ is the sequence of Poisson epochs after $\tau$, shifted by $-\tau$, marked by the turn counts of
their sessions, in order; $\Pi$ is a Poisson($\lambda$) process with i.i.d.\ marks of the law of $T$. $V(t_0)$ is the sum
over the sessions present at $t_0$ of the work still owed to a running request, $c^h_k$ for a waiting request $(j,k)$,
and $c^m_k$ for every turn not yet sent.

\emph{Events.} $\mathcal T_{t_0}$: no follow-up sent at a time $>t_0$ is admitted with a hit (a follow-up that is never
admitted is not a hit); the path is then \emph{trapped} from $t_0$. $\mathcal T=\bigcup_{m\in\mathbb N}\mathcal T_m$, the
event that the path is trapped from some finite time. $\mathcal B_{t_0}=\mathcal T_{t_0}\cap\{\outreq(t)\ge b'\text{ for
every }t\ge t_0\}$.

\paragraph{The constants of the lower side.}
For an integer $b\ge1$ and constants $0<\muone\le\mub$ with $\rhoK<\mub$, put
\begin{equation}\label{A:LF-const}
\begin{gathered}
\varphi=\tfrac12\Big(1-\frac\rhoK\mub\Big),\\
N_b=b-2+m_b,\quad N_g=b-2+m_g,\quad r_g=r_{A_g+1},\\
m_b=\max\Big(1,\Big\lceil\frac{2\lambda E[T-1]\bar z}{1-\rhoK/\mub}\Big\rceil\Big),\\
m_g=\max\Big(1,\Big\lceil\frac{4\lambda E[T-1]\bar z}{1-\rhoK/\mub}\Big\rceil\Big),\\
s_g=N_g\Wmax/\muone+N_g(K-1)(r_g+1)+1,\\
s'_g=s_g+2+\frac{c^m_1}{\muone}+r_g,\\
\delta_E=2^{-N_g(K-1)}e^{-\lambda s_g},\\
\delta_H=\tfrac12\big(1-e^{-\lambda/2}\big)\,G_2\,e^{-\lambda(c^m_1/\muone+r_g)},\\
\cemp=\frac{\delta_Ee^{-\lambda}\varphi}{s'_g},\qquad \chit=\frac{\delta_E\delta_H\varphi}{s'_g},
\end{gathered}
\end{equation}
where
\[A_g=\min\{A\ge0:\lambda E[T-1]E(Z-A)^+\le(1-\rhoK/\mub)/4\}\]
and $r_A=\min\{r\ge A:\ \bar G_>(r)\le\frac12\bar G_>(A)\}$ for $A\ge0$; the minimum exists
(Lemma~\ref{A:LF-Lem8}). $A_g$ exists: $A\mapsto E[(Z-A)^+]$ is continuous ($|E(Z-A)^+-E(Z-A')^+|\le|A-A'|$),
non-increasing, and tends to 0 by dominated convergence ($(Z-A)^+\le Z$, $EZ<\infty$), so the set in its definition is
a closed half-line. $N_b$ and $N_g$ are integers $\ge b-1\ge0$. All the constants are finite and positive ($\delta_H>0$
needs $G_2>0$). Since $D=E[T-1]\bar z$, $N_b=b-2+\max(1,\lceil2\lambda D/(1-\rhoK/\mub)\rceil)$.

\subsection{Theorem~1 in full, Theorem~\texorpdfstring{$1'$}{1'}, and how the proof is assembled}\label{A:sec-arch}%
\label{A:sub-A7}\label{A:sub-A11}\label{A:sub-sharpup}
Theorem~\ref{thm:threshold} in full and Theorem~$1'$ are stated here. Table~\ref{A:tab-map} shows how the proof is
assembled from its steps; the proofs that assemble it are printed at the end of this sub-section.

\begin{enumerate}[label={}, ref={1}, leftmargin=0pt, labelwidth=0pt, labelsep=0pt, itemindent=0pt,
  topsep=\medskipamount]
\item\label{A:TH1-Thm1}\label{thm:threshold-full}\textbf{Theorem~\ref{thm:threshold} in full\twin{A:sec-model}.}
Assume (K$_{\rm fm}$), (C), (R), (Hi), (Sat$^m$-1) and (S$_*$), each bound at every instant of every path. The pool
$\poolM\ge\Emax$ and the hit costs are arbitrary.

\emph{(i) Lower side}\qstatus{THM1I}{ (}{)}. Assume also (I) and $\lambda<\mustar\lmiss$ ($\rhoK<\mustar$); either
retention mode. For $\epsilon\in(0,\mustar-\rhoK)$ put
\[\mu'_1=\min(\muone,\mustar-\epsilon),\qquad\varphi_\epsilon=\tfrac12\Big(1-\frac\rhoK{\mustar-\epsilon}\Big),\]
\[N_\epsilon=b_\epsilon-2+\max\Big(1,\Big\lceil\frac{2\lambda D}{1-\rhoK/(\mustar-\epsilon)}\Big\rceil\Big),\]
and let $\cemp$, $\chit$ be the constants~\eqref{A:LF-const} at $(b,\muone,\mub)=(b_\epsilon,\mu'_1,\mustar-\epsilon)$.
Then for every $\epsilon\in(0,\mustar-\rhoK)$, almost surely, from the given initial state:
\begin{enumerate}[label=(\alph*), ref=(\alph*), leftmargin=*, itemsep=1pt]
\item\label{A:thm1-ia} $\displaystyle\limsup_{t\to\infty}\frac1t\big|\{u\le t:\outreq(u)\ge b_\epsilon\}\big|\le
\frac\rhoK{\mustar-\epsilon}$;
\item\label{A:thm1-ib} $\displaystyle\liminf_{t\to\infty}\frac1t\big|\{u\le t:n(u)\le N_\epsilon\}\big|\ge
\varphi_\epsilon$;
\item\label{A:thm1-ic} $\displaystyle\liminf_{t\to\infty}\frac1t\big|\{u\le t:n(u)=0\}\big|\ge\cemp>0$; hence the
system is empty at arbitrarily large times, no busy period is infinite, and the set of instants at which no request is
outstanding is unbounded and has infinite measure;
\item\label{A:thm1-id} if $G_2=P(T\ge2)>0$: $\liminf_{t\to\infty}\mathrm{Hits}(t)/t\ge\chit>0$ and
\[\liminf_t\frac{\mathrm{Hits}(t)}{\mathrm{Fol}_a(t)}\ge\liminf_t\frac{\mathrm{Hits}(t)}{\mathrm{Fol}_s(t)}\ge
\frac{\chit}{\lambda E[T-1]};\]
the last bound is positive;
in particular infinitely many follow-ups hit;
\item\label{A:thm1-ie} (a) to (d) hold also when the initial state, with the burst sizes and turn counts and the
initial residuals, is a random element of a standard Borel space, almost surely finite and independent of the other
driving data (the burst times stay deterministic).
\end{enumerate}
Every clause of (i) holds for every tool-time law of
finite mean. The constants $\cemp$, $\chit$ depend only on
$b_\epsilon$, $\mu'_1$, $\mustar-\epsilon$, $\lambda$, $K$, the law of $T$, the miss costs and $P_Z$ ($P_Z$ through
$\bar z$ and through its tail, by $A_g$ and $r_g$), and not on $\poolM$, the hit costs, $\muhi$, the sizes, the
retention mode, the bursts or the initial state.
They are explicit, positive, and without content at engine scale.

\emph{(ii) Upper side}\qstatus{THM1II}{ (}{)}. Assume $\lambda>\mustar\lmiss$ ($\rhoK>\mustar$), and keep mode or
$G_2>0$. Neither (I) nor (Sat$^m$-1) is used.
\begin{enumerate}[label=(\alph*), ref=(\alph*), leftmargin=*, itemsep=1pt]
\item\label{A:thm1-iia} $P(\mathcal T)=1$: almost surely there is a finite random time $t^*$ such that no follow-up sent
after $t^*$ is admitted with a hit. Moreover, for every $\epsilon\in(0,\rhoK-\mustar)$,
almost surely $\outreq(t)\ge b'_\epsilon$ for every large $t$.
\item\label{A:thm1-iib} Almost surely
\[\liminf_{t\to\infty}\frac{\outreq(t)}t\ \ge\ \frac{\rhoK-\mustar}{\Wmax}=\frac{\lambda-\mustar\lmiss}
{\lmiss\Wmax}\]
(sessions per unit time), and the same lower bound holds for $n(t)/t$ and for the number of sessions with a waiting request divided by $t$. It is
a lower bound on a $\liminf$, not a growth rate, and not claimed sharp.
\item\label{A:thm1-iic} \emph{In keep mode, a deep enough backlog at a deterministic time persists.} Fix
$\epsilon_0\in(0,\rhoK-\mustar)$ and put $b'=b'_{\epsilon_0}$, $\muinf=\min(\mustar+\epsilon_0,\muhi)$ and
$\rho'\in(\muinf,\rhoK)$. Let $t_0>t_B$ be deterministic and $\delta\in(0,1)$. Put
\[\eta=\frac1{\muhi}\min\Big\{\frac{c_{\min}^2}{2\Wmax},\ \frac{(\rho'-\muinf)c_{\min}}{2\lambda\Wmax}\Big\},\]
\[\Lambda(t_0)=\frac{V(t_0)}{\Wmax}-n_{\rm tool}(t_0)-\frac{\muhi\eta}{c_{\min}}\,n(t_0),\]
\begin{multline*}
v_\delta=\max\Big(\frac\poolM{x_{\min}},b'\Big)+\frac{C_G}{\Wmax}\\
+R_{\max}+\frac{\muhi(\eta C_H+a_\delta)}{c_{\min}},
\end{multline*}
where $C_G\ge0$ (work) and $C_H\ge0$ (count) satisfy $P(G^c)+P(H^c)\le2\delta/3$ for
$G=\{A(s)\ge\rho's-C_G\ \forall s\ge0\}$ and $H=\{N_\Pi(s)\le2\lambda s+C_H\ \forall s\ge0\}$, with $\Pi$ a
Poisson($\lambda$) process marked by i.i.d.\ turn counts, $N_\Pi(s)$ its number of epochs in $(0,s]$ and
$A(s)=\sum_{l\le N_\Pi(s)}\sum_{k\le T_l}c^m_k$ (for instance $C_H=\theta_H^{-1}\log(3/\delta)$ with $\theta_H>0$,
$e^{\theta_H}=1+2\theta_H$, and $C_G=\theta_G^{-1}\log(3/\delta)$ with $\theta_G>0$,
$\lambda(Ee^{-\theta_GW}-1)+\theta_G\rho'=0$, $W=\sum_{k\le T}c^m_k$; Remark~\ref{A:UI-RemL}), and $a_\delta\ge0$
satisfies $(K/\eta)E[(Z-a_\delta)^+]\le\delta/3$. Then, almost surely on the $\mathcal F_{t_0}$-event
$\{\Lambda(t_0)\ge v_\delta\}\cap\{\sigma_0<t_0\}$,
\[P(\mathcal T_{t_0}\mid\mathcal F_{t_0})\ \ge\ P(\mathcal B_{t_0}\mid\mathcal F_{t_0})\ \ge\ 1-\delta .\]
$v_\delta$ depends only on $\lambda$, $\rho'$, $\muinf$, $\muhi$, $P_Z$, the law of $T$, $(c^m_k)$, $c_{\min}$,
$R_{\max}$, $\poolM/x_{\min}$, $b'$, $K$ and $\delta$; not on $t_0$ or on the state. Under (K) the same holds with
\[\Lambda_\infty(t_0)=\frac{V(t_0)}{\Wmax}-n_{\rm tool}(t_0)-\frac{2\muhi\bar z}{c_{\min}}\log\big(1+n(t_0)\big)\]
in place of $\Lambda(t_0)$ and $v_\delta=\max(\poolM/x_{\min},b')+C_G/\Wmax+R_{\max}+\muhi\bar za/c_{\min}+\Gamma_*$,
with $a=\log(3K/\delta)$ and
\begin{multline*}
\Gamma_*=\sup_{s\ge0}\Big[\frac{2\muhi\bar z}{c_{\min}}\log(1+C_H+2\lambda s)\\
-\frac{(\rho'-\muinf)s}{\Wmax}\Big]<\infty.
\end{multline*}
Since $\Lambda(t_0)\le\outreq(t_0)$, the event asks for a backlog of at least $v_\delta$ and more. If no session of the
initial state is in a tool call, $\sigma_0=0$ and $\{\sigma_0<t_0\}$ is the whole space.
\item\label{A:thm1-iid} \emph{Free mode.} (a) and (b) hold; (c) does not: in some instances, for
$\delta<1/(1+\lambda G_2\bar z)$ no $v_\delta$ makes it hold (Proposition~\ref{FM:prop-cx}). Proofs, and a weaker
form of (c): App.~\ref{FM:sec}.
\end{enumerate}

\emph{(iii)} Not covered: $\lambda=\mustar\lmiss$, and $\lambda>\mustar\lmiss$ in free mode with $G_2=0$. Every other
$\lambda$ is covered, by (i) in either mode or by (ii).
\end{enumerate}

\begin{corollary}[Theorem~\ref{thm:threshold} for a fixed-speed server under greedy admission]\label{A:TH1-CorS}
Assume
\begin{itemize}[leftmargin=*,itemsep=1pt]
\item[\textnormal{\textsc{Model}}] \ModelK{} of Definition~\ref{A:modelK} with tool times of finite mean (K$_{\rm fm}$), the work rule (C), and
the size bounds (H1), (H2); the pool $\poolM\ge\Emax$ and the hit costs $0<c^h_k\le c^m_k$ are arbitrary;
\item[\textnormal{\textsc{Greedy}}] greedy FCFS admission: the head is admitted at the first instant at which
$\sum_{\rm running}e+e_{\rm head}\le\poolM$ (no further admission constraint);
\item[\textnormal{\textsc{Speed}}] a fixed-speed server: there is $\mustar\in(0,\infty)$ such that the rates obey (R) and, at every $t$ of
every path, $\sigma(t)=\mustar$ if some request runs at $t$ (and $\sigma(t)=0$ otherwise, since $\sigma_q=0$ for a
request that does not run). Processor sharing at speed $\mustar$, $\sigma_q=\mustar/(\text{number running})$, is one
such server.
\end{itemize}
Then the conclusions of Theorem~\ref{thm:threshold-full} hold with this $\mustar$: (i) if $\lambda<\mustar\lmiss$,
(i)(a) to (e), with (d) when $G_2>0$ (the constants at $(b,\muone,\mub)=(1,\mustar-\epsilon,\mustar-\epsilon)$); (ii) if
$\lambda>\mustar\lmiss$, in keep mode or if $G_2>0$, all of (ii)(a) and (b), (ii)(c) in keep mode, (ii)(d) in free mode.
\end{corollary}

\begin{proof}
We check each hypothesis of Theorem~\ref{thm:threshold-full}: (K$_{\rm fm}$), (C), (R), (Hi), (Sat$^m$-1), (S$_*$),
each at every instant of every path ((Path)), and (I) for part (i).

(K$_{\rm fm}$), (C), (H1), (H2): assumed in \textsc{Model}. (R): assumed in \textsc{Speed}.

(Hi) with $\muhi=\mustar$: $\sigma(t)\in\{0,\mustar\}$ at every $t$, so $\sigma(t)\le\mustar$.

(Sat$^m$-1) with $\muone=\mustar$: at every $t$ at which some request runs, $\sigmam(t)\ge\sigma(t)=\mustar$, because
$\sigmam=\sum_q\sigma_q\,c^m_{k(q)}/w_q$ and $w_q\le c^m_{k(q)}$ by (C) (App.~\ref{A:sec-model}, after (R$_{\rm loc}$)).

(S$_*$) with $b_\epsilon=b'_\epsilon=1$ for every $\epsilon>0$: if some request runs, $\sigmam(t)\ge\mustar\ge
\mustar-\epsilon$ (as for (Sat$^m$-1)); at every $t$, $\sigma(t)\le\mustar\le\mustar+\epsilon$ (as for (Hi)). Both hold
at every $t$, in particular where $\outreq(t)\ge1$.

(I): suppose that at some $t$ no request runs and some request waits. Then the pool holds no reservation, only idle
items, which may all be evicted at an admission (item~\ref{A:modelK-lru}); the head's reservation is at most
$\Emax\le\poolM$ by (H1), so $\sum_{\rm running}e+e_{\rm head}=e_{\rm head}\le\poolM$ holds at $t$, and by \textsc{Greedy} the head
is admitted at $t$. (Admission is an endogenous event fixed by the server's candidate rule of item~\ref{A:modelK-con};
\textsc{Greedy} is a property of that rule on every history, so it holds at every $t$ of every path, as (Path) asks.)

(R$_{\rm loc}$), used by single steps of the proof: by Remark~\ref{A:rem-sigmaprime}, (R) and (Hi) give it for the
truncated rule $\sigma'_q=\sigma_q\min(1,\muhi/\sigma)$, which here equals $\sigma_q$ since $\sigma\le\muhi=\mustar$.

So every hypothesis of Theorem~\ref{thm:threshold-full} holds, (i) under $\lambda<\mustar\lmiss$, (ii) under
$\lambda>\mustar\lmiss$ with keep mode or $G_2>0$, and the corollary is that theorem for this server. In part (i) the
constants are those of~\eqref{A:LF-const} at $(b,\muone,\mub)=(1,\min(\mustar,\mustar-\epsilon),\mustar-\epsilon)
=(1,\mustar-\epsilon,\mustar-\epsilon)$.
\end{proof}

\paragraph{Single-turn arrivals under fixed speed.}\phantomsection\label{A:singleturn}
For the remaining case of Theorem~\ref{thm:threshold}(ii), suppose $G_2=0$.
All fresh arrivals send one request immediately, with work $c_1^m$.
By time $t$ at most $\mustar t/c_1^m$ such requests can have completed in either mode.
The Poisson strong law gives
\[
  \liminf_{t\to\infty}\frac{\outreq(t)}{t}
  \ge \lambda-\frac{\mustar}{c_1^m}
  \ge \frac{\lambda-\lambda_c}{\lmiss\Wmax},
\]
since $\lmiss=1/c_1^m$, $\lambda>\lambda_c$ and $\Wmax\ge c_1^m$.
Only the finitely many initial or burst sessions can send follow-ups, and each can send only finitely many.
This proves both conclusions in the fixed-speed statement without imposing a lower bound on the probability of a follow-up.

\begin{enumerate}[label={}, ref={1$'$}, leftmargin=0pt, labelwidth=0pt, labelsep=0pt, itemindent=0pt,
  topsep=\medskipamount]
\item\label{A:thm1p}\label{A:TH1-Thm1p}\label{A:TH1-Thm1P}\textbf{Theorem~1$'$ (the general form, with two constants\qstatus{THM1P}{; }{}\twin{A:sec-model}).} Assume
(K$_{\rm fm}$) and (C).
\begin{enumerate}[label=(\roman*), ref=1$'$(\roman*), leftmargin=*, itemsep=1pt]
\item\label{A:thm1p-i} Assume also (I); (R$_{\rm loc}$), or (R) with (Hi); (Sat$^m$-1), (Sat$^m$-b) and
$\lambda<\mub\lmiss$. Then, in either mode, Theorem~\ref{thm:threshold}\,(i)(a) to (e) hold with $b$, $\muone$, $\mub$
in place of $b_\epsilon$, $\mu'_1$, $\mustar-\epsilon$: with $\varphi=\frac12(1-\rhoK/\mub)$,
$N=N_b=b-2+\max(1,\lceil2\lambda D/(1-\rhoK/\mub)\rceil)$, and $\cemp$, $\chit$ of~\eqref{A:LF-const}.
No upper bound on the rate is used: the process is a member of the class $\mathfrak X_0$ of
Definition~\ref{A:TS-X0}.
\item\label{A:thm1p-ii} Assume also (R), (Hi), (U$_\infty$), $\lambda>\muinf\lmiss$, and keep mode or $G_2>0$. Then
$P(\mathcal T)=1$ and $\outreq(t)\ge b'$ for every large $t$; $\liminf_t\outreq(t)/t\ge(\rhoK-\muinf)/\Wmax$, with the
same bound for $n(t)/t$ and for the number of sessions with a waiting request divided by $t$; and
in keep mode, (ii)(c) holds with the given $b'$, $\muinf$ and any $\rho'\in(\muinf,\rhoK)$. (I) and
(Sat$^m$-1) are not used.
\item\label{A:thm1p-iii} Nothing is claimed for $\lambda$ with $\mub\lmiss\le\lambda\le\muinf\lmiss$ (no $\lambda$ when $\mub>\muinf$; then (i) and (ii) cover every $\lambda$, in free mode if $G_2>0$).
\end{enumerate}
\end{enumerate}

\paragraph{The main text's assumptions, and the rates of Theorem~$1'$.} The main text's statement (\textsc{Model},
\textsc{Greedy}, \textsc{Speed}) follows from Corollary~\ref{A:TH1-CorS}. Theorem~$1'$ uses no single saturated rate: its lower side asks for a miss-valued rate of at least
$\mub$ with at least $b$ requests outstanding, by (Sat$^m$-b), and its upper side for a total rate of at most $\muinf$
with at least $b'$ requests outstanding, by (U$_\infty$). So the single threshold $\mustar\lmiss$ of Theorem~\ref{thm:threshold} is where the
two sides meet.

\paragraph{How the proof is assembled.}
Table~\ref{A:tab-map} lists the steps from which Theorem~\ref{thm:threshold} is assembled, clause by clause: where
each step is stated, the hypotheses it uses, and where its proof is printed. Theorem~\ref{thm:threshold} follows from Theorem~$1'$ at $(b_\epsilon,\mu'_1,\mustar-\epsilon)$ on the lower
side and at $(b'_\epsilon,\min(\mustar+\epsilon,\muhi))$ on the upper side. The new step is the upper side's: the miss
certificate (App.~\ref{A:sec-hitrule}) makes the process $X^F$, in which every follow-up sent after a deterministic
$t_0$ is declared a miss, agree with $X$ on the event that at every such send the outstanding requests of the other
sessions, counted at $x_{\min}$ each, and the sender's item exceed the pool (Lemma~\ref{A:UI-LemCpp}); the exit bound
(Lemma~\ref{A:UI-LemEfminf}) shows that this event has conditional probability at least $1-\delta$ given
$\mathcal F_{t_0}$ when a functional of the state at $t_0$ (a lower bound on the outstanding requests) is at least $v_\delta$ and every initial tool call has ended
(App.~\ref{A:sub-trap}). \emph{Classical:} Little's law, here an inequality
(Theorem~\ref{A:LL-Thm2}); the strong law and a martingale strong law (Lemma~\ref{A:TS-LemM}); the stack property
of LRU \citep{mattson1970evaluation}, in Lemma~\ref{A:ST-A1}; L\'evy's conditional Borel-Cantelli lemma and upward
theorem, in the proof of Proposition~\ref{A:UI-St2}. \emph{Routine:} the measurability of the construction, of its
event times and of its stopping times (Remark~\ref{A:G0}; Lemmas~\ref{A:ST-N} and~\ref{A:T1-PathMeas}); the two
truncations (Lemmas~\ref{A:T1-TruncAdm} and~\ref{A:UI-LemT}); and the change of units (Lemma~\ref{A:UI-Lem0p}).

\begin{table*}[t]
\caption{How the proof of Theorem~\ref{thm:threshold} is assembled. Each row is a step: where it is stated in this
paper, the hypotheses it uses (App.~\ref{A:sub-A1},
App.~\ref{A:sub-A5}), and where its proof is printed. An indented row is a step of the row above
it.}\label{A:tab-map}
\footnotesize
\begin{tabular}{@{}>{\raggedright\arraybackslash}p{0.11\textwidth}>{\raggedright\arraybackslash}p{0.36\textwidth}%
>{\raggedright\arraybackslash}p{0.31\textwidth}>{\raggedright\arraybackslash}p{0.14\textwidth}@{}}
\toprule
clause & step & hypotheses it uses & proof printed in\\
\midrule
(i)(a) to (e) & Theorem~$1'$\,(i) at $(b_\epsilon,\mu'_1,\mustar-\epsilon)$, through the truncated rule of
Remark~\ref{A:rem-sigmaprime} & (K$_{\rm fm}$), (C), (R), (Hi), (I), (Sat$^m$-1), (S$_*$), $\rhoK<\mustar$ &
App.~\ref{A:sec-arch}\\
\quad Theorem~$1'$\,(i) & Theorem~\ref{A:LF-Thm1}, with Theorems~\ref{A:LL-Thm1}
 and~\ref{A:LL-Thm3} & (K$_{\rm fm}$), (C), (I), (R$_{\rm loc}$) or (R)
with (Hi), (Sat$^m$-1), (Sat$^m$-b), $\lambda<\mub\lmiss$ & App.~\ref{A:sec-arch}\\
\quad\quad clause (a) & Theorem~\ref{A:LL-Thm1}: a balance of the work at miss cost & (K$_{\rm any}$), (I), (C),
(R$_{\rm loc}$), (Sat$^m$-b) & App.~\ref{A:sub-A5}\\
\quad\quad clause (b) & Theorem~\ref{A:LL-Thm3}, with Little's inequality, Theorem~\ref{A:LL-Thm2} & (K$_{\rm fm}$),
(I), (C), (R$_{\rm loc}$), (Sat$^m$-b) & App.~\ref{A:sub-A5}\\
\quad\quad (c) to (e) & good instants, emptying, a hit from an empty state (Lemmas~\ref{A:LF-Lem4}
to~\ref{A:LF-Lem11}), with Lemmas~\ref{A:LF-Lem6} and~\ref{A:LF-Lem7} & (K$_{\rm fm}$), (I), (C), (R$_{\rm loc}$), (Sat$^m$), ($\rho$); (G$_2$) for (d) &
App.~\ref{A:sub-A6}\\
(ii)(a) & Corollary~\ref{A:UI-St5ii}: Proposition~\ref{A:UI-St2} with (U$_\infty$) from
(S$_*$) and (Hi) & (K$_{\rm fm}$), keep mode, (C), (R), (Hi), (S$_*$), $\rhoK>\mustar$ & App.~\ref{A:sec-arch}\\
\quad the trap & Proposition~\ref{A:UI-St2}: reachability (Lemma~\ref{A:FM-LemDfm}) and the
conditional Borel-Cantelli lemma & (K$_{\rm fm}$), keep mode, (C), (R), (Hi), (U$_\infty$), $\lambda>\muinf\lmiss$ &
App.~\ref{A:sub-trap}\\
\quad the exit bound & Lemma~\ref{A:UI-LemEfminf}, with Lemmas~\ref{A:UI-LemA}
to~\ref{A:FM-Eq01} and~\ref{A:LF-Lem6} & as the trap, in normalized units, at a deterministic $t_0>t_B$ &
App.~\ref{A:sub-trap}\\
\quad the coupling & Lemma~\ref{A:UI-LemCpp}: $X=X^F$ (Definition~\ref{A:UI-DefXF}) by the
miss certificate & keep mode; the rules of Definition~\ref{A:modelK}; the truncated rule of Lemma~\ref{A:UI-LemT} &
App.~\ref{A:sub-trap}\\
\quad the certificate & Lemma~\ref{A:ST-A2b}, from the hit rule, Lemma~\ref{A:ST-A1}
 & the rules of Definition~\ref{A:modelK}, either mode; (H1), (H2) & App.~\ref{A:sec-hitrule}\\
(ii)(b) & Corollary~\ref{A:UI-St3}, with Lemma~\ref{A:FM-LemO} & as the trap & App.~\ref{A:sec-steps}\\
(ii)(c) & Proposition~\ref{A:UI-St4}: Lemma~\ref{A:UI-LemEfminf} in theorem units, by
Lemma~\ref{A:UI-Lem0p}, with Remarks~\ref{A:UI-RemEinf} and~\ref{A:UI-RemL} & as the trap, at $(b'_{\epsilon_0},\min(\mustar+\epsilon_0,\muhi))$ & App.~\ref{A:sec-steps}\\
(ii)(d) & Corollary~\ref{FM:cor}: Theorem~\ref{FM:thm}, by the waiting set (Lemma~\ref{FM:lem-wait}) and the
free-mode coupling (Lemma~\ref{FM:lem-coup}); (c) fails: Proposition~\ref{FM:prop-cx} & (K$_{\rm fm}$), free mode,
(C), (R), (Hi), (S$_*$), $G_2>0$, $\rhoK>\mustar$ & App.~\ref{FM:sec}\\
(iii) & (i) and (ii) together & none beyond those of (i) and (ii) & App.~\ref{A:sec-arch}\\
\bottomrule
\end{tabular}
\end{table*}

\begin{proof}[Proof of Theorem~1$'$\,(i)]
Assume the hypotheses of Theorem~1$'$\,(i). They are those of Theorem~\ref{A:LF-Thm1}: if (R) and (Hi) are assumed in place of (R$_{\rm loc}$), the
truncated rule $\sigma'_q=\sigma_q\min(1,\muhi/\sigma)$ obeys (R$_{\rm loc}$) and builds $X$ with the same rates along
the path (Remark~\ref{A:rem-sigmaprime}); (I), (Sat$^m$-1) and (Sat$^m$-b) are statements along the path and do not
change, so the theorem applies to $\sigma'$, and its conclusions are statements about $X$; (Sat$^m$-1) and (Sat$^m$-b) with $0<\mu_1\le\mu_b$ are (Sat$^m$),
and $\lambda<\mu_b\lmiss$ is ($\rho$). Theorem~\ref{A:LF-Thm1}(a) to (e) are the clauses (i)(a) to (e), with the
constants $\varphi$, $N_L$, $\cemp$, $\chit$. Clauses (a) and (b) are also Theorems~\ref{A:LL-Thm1}(b)
and~\ref{A:LL-Thm3}(b), which use neither (Sat$^m$-1) nor $\mu_1\le\mu_b$. The retention mode is used nowhere in
App.~\ref{A:sub-A5} and~\ref{A:sub-A6}, so the conclusions hold in either mode.

\emph{No upper bound on the rate is used.} Under (R$_{\rm loc}$), with rates measurable, non-negative, non-anticipating
and locally integrable on every history, and admissions by the truncated admission rule, whose legality test does not
involve rates, the process $X$ is a member of the class $\mathfrak X_0$ (App.~\ref{A:sub-A2},
Definition~\ref{A:classX0}). Every step of App.~\ref{A:sub-A5} and~\ref{A:sub-A6} is a statement about this $X$. Where
a rate enters, it enters through a lower bound ((Sat$^m$-1) or (Sat$^m$-b)), through the accounting
\eqref{A:LL-eqWorkInt}, which needs only local integrability, or through the construction, which (R$_{\rm loc}$) makes
well defined. Lemma~\ref{A:LF-Lem6} asks (K$_{\rm fm}$) and (R$_{\rm loc}$), no bound on the rates, and its proof uses
of the process only the construction and Lemma~\ref{A:LL-FactLF}. So no step uses an upper bound on $\sigma$.
\end{proof}

\begin{proof}[Proof of Theorem~1\,(i)(a) to (e)]
Assume the hypotheses of clause (i) of Theorem~\ref{thm:threshold-full}. Let $\rhoK<\mustar$ and
$\epsilon\in(0,\mustar-\rhoK)$. Replace the server's rule by its truncation
$\sigma'_q=\sigma_q\min(1,\muhi/\sigma)$, the rule of Remark~\ref{A:rem-sigmaprime} (Lemma~\ref{A:UI-LemT} with
$\gamma\equiv1$, in theorem units), with the truncated admission rule. It is
bounded by $\muhi$ on every history, hence locally integrable on every history as (R$_{\rm loc}$) asks, and the process
it produces is $X$, with the same rates along the path; so $\sigmam$ along the path is unchanged. (Hi) is used in this
part only to make the rule locally integrable on every history. Along the path of $X$: (Sat$^m$-1) holds with
$\mu'_1=\min(\mu_1,\mustar-\epsilon)$, since $\sigmam\ge\mu_1\ge\mu'_1$ whenever a request runs; (Sat$^m$-b) holds with
$b=b_\epsilon$ and $\mu_b=\mustar-\epsilon$, by (S$_*$); and $0<\mu'_1\le\mu_b$. So (Sat$^m$) holds with
$(b_\epsilon,\mu'_1,\mustar-\epsilon)$, and $\rhoK<\mustar-\epsilon=\mu_b$. Theorem~\ref{A:LF-Thm1}, with
Theorem~\ref{A:LL-Thm3} for (b), gives clauses (a) to (e) with these $b$, $\mu'_1$, $\mu_b$: the level of (b) is $N_L$
at $(b_\epsilon,\mustar-\epsilon)$, which is $N_\epsilon$, the fraction is $\varphi_\epsilon$, and the constants of (c)
and (d) are $\cemp$, $\chit$ at $(b_\epsilon,\mu'_1,\mustar-\epsilon)$. Nothing in these lines uses the tool-time law,
so they apply under (K$_{\rm fm}$) as under (K). For each $\epsilon$ the conclusions hold almost surely, with a
null set that may depend on $\epsilon$; Theorem~\ref{thm:threshold} states them in this order, for every $\epsilon$,
almost surely.
\end{proof}

\paragraph{Proof of Theorem~1$'$\,(ii).}\label{A:TH1-Thm1pii}
Theorem~\ref{A:thm1p}\,(ii) (a \status{THM1P}) assumes (K$_{\rm fm}$), (C), (R), (Hi), (U$_\infty$), keep mode and
$\lambda>\muinf\lmiss$. Proposition~\ref{A:UI-St2} gives $P(\mathcal T)=1$ and $\outreq(t)\ge b'$ for every large $t$,
almost surely. Corollary~\ref{A:UI-St3} gives $\liminf_t\outreq(t)/t\ge(\rhoK-\muinf)/\Wmax$ almost surely, with the
same bound for $n(t)/t$ and for the number of sessions with a waiting request divided by $t$. Proposition~\ref{A:UI-St4}
gives the conditional bound of Theorem~\ref{thm:threshold}\,(ii)(c) with the given $b'$ and $\muinf$ and any
$\rhoK'\in(\muinf,\rhoK)$, in its form (a) (its $\Lambda_\eta$ is the $\Lambda$ of (ii)(c)), and under (K) also in its
form (b). None of the three uses (I) or (Sat$^m$-1).

\begin{corollary}[The sharp form, upper side\qstatus{USHARP}{; }{}\twin{A:UI-St5ii}]\label{A:UI-St5ii}
Assume (K$_{\rm fm}$), (C), (R), (Hi) and (S$_*$). (ii) If $\lambda>\mustar\lmiss$, then in keep mode $P(\mathcal T)=1$:
almost surely there is a finite random time $t^*$ such that no follow-up sent after $t^*$ is admitted with a hit; and
$\liminf_t\outreq(t)/t\ge(\rhoK-\mustar)/\Wmax$ almost surely. (I) and (Sat$^m$-1) are not used. (iii) With the lower
side, part (i) (Theorem~\ref{A:TH1-Thm1}\,(i), proved in App.~\ref{A:sub-A7}, which assumes also (I) and
(Sat$^m$-1)), only $\lambda=\mustar\lmiss$ is left out; free mode: Corollary~\ref{FM:cor}.
\end{corollary}

\begin{proof}
(ii) Keep mode, $\rhoK>\mustar$. Let $\epsilon\in(0,\rhoK-\mustar)$, $b'=b'_\epsilon$ and
$\muinf=\min(\mustar+\epsilon,\muhi)$. Then $\muinf\in(0,\muhi]$ (as $\mustar>0$). At every $t$ with
$\outreq(X(t))\ge b'_\epsilon$, $\sigma\le\mustar+\epsilon$ by (S$_*$) and $\sigma\le\muhi$ by (Hi), so (U$_\infty$)
holds. And $\rhoK>\mustar+\epsilon\ge\muinf$. Proposition~\ref{A:UI-St2} gives $P(\mathcal T)=1$.
Corollary~\ref{A:UI-St3} gives, almost surely, $\liminf_t\outreq(t)/t\ge(\rhoK-\muinf)/\Wmax\ge
(\rhoK-\mustar-\epsilon)/\Wmax$. Along $\epsilon_j=(\rhoK-\mustar)/(j+1)$, $j\ge1$, the countably many null sets give
$\liminf_t\outreq(t)/t\ge(\rhoK-\mustar)/\Wmax$ almost surely. (I) and (Sat$^m$-1) are not used. (iii) By (i) and (ii),
every $\lambda\ne\mustar\lmiss$ is covered, for (ii) in keep mode.
\end{proof}

\paragraph{Proof of Theorem~\ref{thm:threshold}\,(ii).}\label{A:TH1-C2}
Assume the hypotheses of Theorem~\ref{thm:threshold}, keep mode and $\rhoK>\mustar$. \emph{(ii)(a).} The first
sentence is Corollary~\ref{A:UI-St5ii}\,(ii). For the moreover clause fix $\epsilon\in(0,\rhoK-\mustar)$; as in the
proof of Corollary~\ref{A:UI-St5ii}, (U$_\infty$) holds with $b'_\epsilon$ and $\muinf=\min(\mustar+\epsilon,\muhi)$,
and $\rhoK>\muinf$; the moreover clause of Proposition~\ref{A:UI-St2} then gives, almost surely, $\outreq(t)\ge
b'_\epsilon$ for every large $t$. \emph{(ii)(b).} The bound for $\outreq(t)/t$ is Corollary~\ref{A:UI-St5ii}\,(ii). For
$n(t)/t$ and for the number of sessions with a waiting request divided by $t$, repeat the argument of the proof of
Corollary~\ref{A:UI-St5ii}\,(ii) from the application of Corollary~\ref{A:UI-St3} on, with the bounds of
Corollary~\ref{A:UI-St3} for these two quantities in place of its bound for $\outreq(t)/t$. \emph{(ii)(c).} Fix $\epsilon_0\in(0,\rhoK-\mustar)$ and put
$b'=b'_{\epsilon_0}$ and $\muinf=\min(\mustar+\epsilon_0,\muhi)$. As in the proof of Corollary~\ref{A:UI-St5ii} with
$\epsilon_0$ for $\epsilon$, $\muinf\in(0,\muhi]$, (U$_\infty$) holds and $\rhoK>\mustar+\epsilon_0\ge\muinf$.
Proposition~\ref{A:UI-St4} with these $b'$, $\muinf$ and any $\rhoK'\in(\muinf,\rhoK)$ gives (ii)(c), in the form (a)
for tool times of finite mean (its $\Lambda_\eta$ is the $\Lambda$ of (ii)(c)) and in the form (b) under (K). Neither (I) nor (Sat$^m$-1) is used.

\paragraph{Theorem~\ref{thm:threshold}\,(iii).}
Every $\lambda\ne\mustar\lmiss$ is covered: by part (i) in either mode (App.~\ref{A:sub-A7}) and by
part (ii) in
keep mode. At $\lambda=\mustar\lmiss$ neither side applies: the lower side needs $\rhoK<\mustar-\epsilon$ for some
$\epsilon>0$, and the upper side assumes $\rhoK>\mustar$. In free mode, (ii)(a), (b) hold if $G_2>0$ and (ii)(c) fails (App.~\ref{FM:sec}).

\subsection{The hypotheses and the engines}\label{app:hypotheses}
Table~\ref{tab:mapping} sets the model's rules beside both engines. Table~\ref{tab:hyp} gives each
hypothesis of Theorem~\ref{thm:threshold} in full in words, what it asks of an engine, and its status on the engines
tested, and maps the model's quantities to the engines'. No engine is shown to meet the hypotheses. The burst tests and the coarse cuts were run before Theorem~\ref{thm:threshold} was proved; the deep-queue
measurement, the 12\,h cuts, the lifetime tests and the shared-prefix test were run after it. The threshold holds unchanged in a variant with partial matches and
eviction from a context's tail, under first come, first served admission and no refresh, with a hit read as full reuse
below the threshold and no reuse in the trap (App.~\ref{PP:sec}).

\paragraph{A reading of the engines' source.} We read the scheduler and cache code of SGLang 0.5.22 and vLLM 0.32.0,
under our tests' flags, against the hypotheses; this is a source reading, not a measurement, and the code S of
Table~\ref{tab:mapping} and of Table~\ref{tab:hyp} marks what it found (the functions read are named in
App.~\ref{RT:sec}). At SGLang 0.5.22, admission follows a first-come policy with no sorting; the longest cached
prefix is reused, and a finished request is inserted in the cache; eviction of unlocked leaves is in the full
component of the unified radix tree; a running decode request can be retracted. The default tree core is a compiled
extension, which we did not read, so SGLang's eviction order and its page size are not established by this reading. At
vLLM 0.32.0, admission is over the first-come request queue; matching is over chained hashes of 16-token blocks;
eviction pops the free-block queue to which freed blocks are returned in reverse order; preemption chooses the request
admitted last. Not read at either version: the command-line default layers, the mapping to the reported
cached-token count, the model's cache specification and the memory profiling that sets the native pool size. Our
reading notes tie each statement to a file and line of the engine's source. App.~\ref{PP:sec} covers partial matches and
eviction from a context's tail in the model; App.~\ref{PE:sec} treats
preemption: under preemption, part~(ii) of Theorem~\ref{thm:threshold} holds at first admission in keep mode in a model
with vLLM's order of preemption and re-entry (growth in whole blocks at decode
steps is not covered), and part~(i) can fail.

\paragraph{A probe of both engines.} With a pool of 65,536 tokens, we sent each engine requests one at a time, five
repetitions of each sequence. Six expectations, derived from the source-level analysis above, held, each in 5 of 5 repetitions. After a request finished, its repeat reported all but 1 (SGLang) or 8
(vLLM) of its 4,104 prompt tokens as cached. When the pool had to evict, each engine took tokens from the least recently
used context. That context kept a prefix of 8,192 (SGLang) or 12,256 (vLLM) of its 16,392 tokens, and its repeat was
reported as that partial match: both engines evict from a context's tail, the setting of App.~\ref{PP:sec}. The probe
says nothing about load, admission order, preemption or other versions; on SGLang the order is that measured at these
sequences, not a reading of its compiled core.

\IfFileExists{sections/lean/tab_modelengines.tex}{\input{sections/lean/tab_modelengines}}{}

\subsection{The construction and the tools}\label{A:sec-constr}\label{A:sub-A2}\label{A:sec-tools}\label{A:sub-A4}

The hypotheses on the server are assumed along the path of $X$. The upper side compares $X$ with a process that has
histories $X$ never has (App.~\ref{A:sub-A8}), and on those histories nothing shows that the server's candidate
admission is legal or that its rate is bounded. Two truncations, of the admission rule and of the rate rule, make the
rule legal and bounded on every history without changing $X$. This sub-section defines them and the class of processes
they build, and fixes the units of the upper-side proofs.

It states the truncations and the tools that the printed proofs use (where each proof is printed: the head of this
appendix).

\paragraph{Legal admissions.}
A \emph{miss-declaration rule} $\phi$ is a fixed measurable rule of the history that, at a candidate admission of a
request, either declares it a miss or declares nothing; $X$ has the rule that declares nothing. Fix $\phi$. The state
after the $n$-th event (the running requests, the waiting requests in the order $\prec$ of their sends, the
reservations, the idle items with their sizes and recency order) is a measurable function of $\mathcal E_n$: the history
lists every event, and the size vectors are revealed at the arrivals. A candidate admission at $(\mathcal E_n,U)$, at a
time $\tau\in[t_n,\infty)$, is \emph{legal for $\phi$} if in that state (a) the admitted request is the head;
(b) $\sum_{\rm running}e+e_{\rm head}\le\poolM$; (c) its hit decision is the one the rules give after $\phi$ has been
applied to the candidate (hit if its session's item is resident and $\phi$ declares no miss; a declared miss discards the
item), and the evicted items are those that LRU eviction on demand removes (idle items in increasing recency until
(Inv) holds with the new reservation added). The replacement by $\phi$ is applied to the candidate before the legality
test: a candidate that $\phi$ declares a miss is tested with the decision ``miss'', whether or not its session's item is
resident. Legality is a measurable condition on $(\mathcal E_n,U)$. The \emph{truncated admission rule} keeps a legal
candidate admission and replaces an illegal one by ``no candidate admission'' (admission time $+\infty$); the candidate
completions are not affected. It is again a measurable function of $(\mathcal E_n,U)$, non-anticipating, on every
history.

\begin{definition}[The class $\mathfrak X_0$\twin{A:TS-X0}]\label{A:TS-X0}\label{A:classX0}
$\mathfrak X_0$ is the class of processes built from the driving data of (K$_{\rm fm}$) and $U$ by the construction of
item~\ref{A:modelK-con}, with the arrival and tool-call mechanism of items~\ref{A:modelK-arr} to \ref{A:modelK-tool}
(turn $k+1$ is sent at $L_{j,k}+Z_{j,k}$; the data revealed at an event are those listed in item~\ref{A:modelK-con}),
with the rules of Definition~\ref{A:modelK} except that the hit decision at an admission may be replaced by ``miss'' by a
miss-declaration rule $\phi$, with the truncated admission rule, and with rates given by any measurable, non-negative,
non-anticipating rule of $(\mathcal E_n,U,t-t_n)$ that is locally integrable on every history. $\mathfrak X$ is the
subclass built with the truncated rate rule $\sigma'_q=\sigma_q\min(1,\muhi/\sigma)$ of Remark~\ref{A:rem-sigmaprime}.
\end{definition}

For a member of $\mathfrak X_0$ the construction is defined: on each history the candidate completion of a running
request $q$ with remaining work $\omega_q$ at $t_n$ is the first $r\ge t_n$ with $\int_{t_n}^r\sigma_q=\omega_q$; it
exists or is $+\infty$, it is a measurable function of $(\mathcal E_n,U)$, and it is $>t_n$, because $\omega_q>0$ and
the integral is continuous in $r$ and 0 at $r=t_n$. Every member is locally finite almost surely (Lemma~\ref{A:LL-FactLF},
which counts events by requests and uses no rate).
The construction, its local finiteness, and Lemmas~\ref{A:ST-N} and \ref{A:T1-PathMeas} hold verbatim, with the same
proofs, when finitely many tool times are given the value $+\infty$: such a tool call never ends, since its end time
$L_c+Z_c=+\infty$ is never the earliest object, and the candidate rule, the next-arrival rule and the tie rule are
unchanged. In Lemma~\ref{A:T1-PathMeas}\,(a) the map $\Phi$ is then defined and measurable with the tool times ranging
over $[0,\infty]$. This is how these lemmas are applied below to the processes $Y'$ in which some $Z_c$ is replaced by
$+\infty$.

\begin{lemma}[The truncated admission rule\twin{A:T1-TruncAdm}]\label{A:T1-TruncAdm}
(i) Under (R$_{\rm loc}$), the process $X''$ built from the same data and $U$ with the truncated admission rule is $X$,
event by event, with the same revealed data; so $X\in\mathfrak X_0$.
(ii) Every process built by the construction with the truncated admission rule, whatever its rate rule and its
miss-declaration rule, obeys FCFS without skipping and (Inv) at every event state; by (Inv) and (H1), at most $R_{\max}$
of its requests run in any event state.
\end{lemma}
\begin{proof}
(i) Suppose the first $n$ events of $X$ and $X''$ agree, with the same revealed data, so both have the history
$\mathcal E_n$ of $X$. If the candidate admission of $X$ at $(\mathcal E_n,U)$ is legal, it is kept and is the same in
both. If it is illegal, it is not the $(n+1)$-th event of $X$ (every event of $X$ obeys the rules of
Definition~\ref{A:modelK}), so the $(n+1)$-th event of $X$ is another object that precedes it in the event order, and
that object is still the earliest once the candidate admission is removed. The next arrival, the ends of the tool calls
in progress and the candidate completions (the same rate rule, on the same history) are the same in both. So the
$(n+1)$-th events agree, with the same revealed data, and by induction $X''=X$ event by event. If $X$ has only $n$
events, the same comparison shows that $X''$ has no $(n+1)$-th event.

(ii) Let $Y$ be such a process. Every admission of $Y$ is a legal candidate admission, so by (a) only the head is
admitted: no request is admitted while an earlier one waits. (Inv) holds at every event state of $Y$, by induction over
its events. Event~0 is the initial state, which obeys (Inv) (item~\ref{A:modelK-init}). An arrival, a send or the end of
a tool call does not change the pool. At an admission, the request's own item is removed if resident (a hit, or a
declared miss that discards it), and idle items are evicted in increasing recency until (Inv) holds with the new
reservation added, by (c); the loop stops at the latest when every idle item is evicted, because of (b). At a
completion of $q$, the reservation $e_q$ leaves the running set and at most the item $x_q\le e_q$ (H2) is inserted (none
for a final turn in free mode), and the session has no other idle item (its item was removed at the admission of $q$, or
was not resident); so the left side of (Inv) does not grow. Hence $Y$ obeys (Inv), and by (Inv) and (H1) at most
$R_{\max}$ of its requests run at any event state.
\end{proof}

\begin{lemma}[Non-anticipation (N)\twin{A:ST-N}]\label{A:ST-N}
Let $Y$ be $X$ or a member of $\mathfrak X_0$. For every $t$ and every $(m,k)$: on the event that the tool call $(m,k)$
has not ended by $t$ ($L_{m,k}+Z_{m,k}>t$, which includes $L_{m,k}>t$), the path of $Y$ up to $t$ (all events at times
$\le t$, with the data revealed at them) equals the path up to $t$ of the process built by the same rules from the same
data with $Z_{m,k}$ replaced by $+\infty$; and the path up to $t$ does not depend on arrivals after $t$.
\end{lemma}
\begin{proof}
Let $Y'$ be built from the same data and the same $U$ with $Z_{m,k}=+\infty$. By induction on $n$: as long as none of
the first $n$ events of $Y$ is the end of the tool call $(m,k)$, the first $n$ events of $Y$ and $Y'$ coincide, with the
same revealed data. For $n=0$ both start from the initial state. If the histories agree after $n$ events, the candidates
agree (the same function of $\mathcal E_n$ and $U$), the next arrivals agree, and the sets of tool calls in progress
agree with the same end times, except that the end of $(m,k)$, if in progress, is $L_{m,k}+Z_{m,k}$ in $Y$ and
$+\infty$ in $Y'$. If the $(n+1)$-th event of $Y$ is not the end of $(m,k)$, it is the earliest (after the tie rule)
among objects whose times are equal in $Y$ and $Y'$, and in $Y'$ the end of $(m,k)$ is later; so the $(n+1)$-th event of
$Y'$ is the same event, and it reveals the same data. On $\{L_{m,k}+Z_{m,k}>t\}$ every event of $Y$ at a time $\le t$
precedes the end of $(m,k)$, so the paths agree up to $t$. For the second clause: in each step the next arrival competes
only through its time; if it is after $t$, its value does not decide whether the $(n+1)$-th event is at a time $\le t$,
nor which event that is. So the events at times $\le t$ depend on the arrivals only through the epochs $\le t$ and the
data revealed at them.
\end{proof}

\begin{lemma}[Path measurability\twin{A:T1-PathMeas}]\label{A:T1-PathMeas}
Let $Y$ be $X$ or a member of $\mathfrak X_0$.
(a) The path of $Y$ is a measurable function $\Phi(s,\xi)$ of the initial state $s$ and of the other driving data and
$U$, written $\xi$.
(b) For every deterministic $t\ge0$ the path of $Y$ up to $t$ is a measurable function of the Poisson epochs in
$[0,t]$, the turn counts and size vectors of the sessions arrived by $t$ (initial and burst sessions included), $U$ and
the tool times. On $\{N(t)=\ell\}$ only $T_1,\dots,T_\ell$ among the fresh turn counts, and only the tool times of the
sessions arrived by $t$, enter.
\end{lemma}
\begin{proof}
(a) The initial state is event~0, and each later event (its time, kind, session, request, hit decision, evicted items
and revealed data) is a measurable function of the history before it, of $U$ and of the driving data: the candidate is a
measurable function of $\mathcal E_n$ and $U$; the next arrival and the next end of a tool call are measurable functions
of the data and of $\mathcal E_n$; the earliest of these, after the fixed tie rule, is a measurable choice. The path is
the sequence of these histories, a countable composition of measurable maps of $(s,\xi)$.

(b) Fix $t$ and let $Y^{(t)}$ be built by the same construction from the same data and $U$ with every arrival after $t$
(fresh or burst) deleted. By the induction of Lemma~\ref{A:ST-N}, the events of $Y$ and $Y^{(t)}$ at times $\le t$
coincide, with the same revealed data. Suppose the first $n$ events agree. The candidate is the same function of
$\mathcal E_n$ and $U$, and the ends of the tool calls in progress are the same; the two processes differ only in the
arrivals after $t$, which $Y^{(t)}$ lacks. If the $(n+1)$-th event of $Y$ is at a time $\le t$, it is not such an
arrival, and it is the earliest object of $Y$, so it is also the earliest object of $Y^{(t)}$, whose objects are a
subset of those of $Y$. If it is at a time $>t$, every object of $Y$ is at a time $>t$, so is every object of
$Y^{(t)}$, and neither process has a further event at a time $\le t$. The process $Y^{(t)}$ is built only from the
epochs in $[0,t]$, the turn counts and size vectors of the sessions arrived by $t$ (initial and burst sessions
included), $U$ and the tool times of these sessions, by the countable composition of measurable maps of (a); so its
path up to $t$, which is the path of $Y$ up to $t$, is a measurable function of these data. On $\{N(t)=\ell\}$ the fresh
sessions arrived by $t$ are those with labels $1,\dots,\ell$, so only $T_1,\dots,T_\ell$ and the tool times of sessions
arrived by $t$ enter.
\end{proof}

\begin{lemma}[Normalization\twin{A:UI-Lem0p}]\label{A:UI-Lem0p}
Assume (C) with costs $(c^h_k,c^m_k)$, (R), (Hi) and (U$_\infty$). Divide every cost and every rate by $\muhi$:
$\tilde c^h_k=c^h_k/\muhi$, $\tilde c^m_k=c^m_k/\muhi$, $\tilde\sigma_q=\sigma_q/\muhi$. The process is the same, with
the same path. It satisfies (C) with the costs $\tilde c$, (R), (Hi) with the constant 1, and (U$_\infty$) with
$(b',\beta)$, $\beta=\muinf/\muhi\in(0,1]$. For the new costs $\tilde\lambda_{\rm miss}=\muhi\lmiss$ and
$\tilde\rho=\rhoK/\muhi$, so $\lambda>\muinf\lmiss$ reads $\tilde\rho>\beta$.
\end{lemma}
\begin{proof}
A running request completes when $\int\sigma_q$ reaches $w_q$, which happens exactly when $\int\tilde\sigma_q$ reaches
$\tilde w_q=w_q/\muhi$. So every candidate completion time is unchanged; the other candidate objects (admissions,
arrivals, ends of tool calls) do not involve costs or rates; by induction over events every event, hence the path, is
unchanged. The new rates are the old rule divided by a constant: measurable, non-negative, non-anticipating, on every
history. The bounds of (Hi) and (U$_\infty$) are divided by $\muhi$, and $\outreq$ is a path quantity, unchanged.
$0<\tilde c^h_k\le\tilde c^m_k$ and $\tilde c^h_1=\tilde c^m_1$. $\tilde\lambda_{\rm miss}=1/\sum_kG_k\tilde c^m_k=
\muhi\lmiss$.
\end{proof}

\emph{Normalized units.} The upper-side proofs (App.~\ref{A:sub-A8} and App.~\ref{A:sec-steps}) are written in normalized
units: $\muhi=1$, the bound of (U$_\infty$) is $\beta$, and $\rhoK$, $\rho'$, $c_{\min}$, $c^m_k$, $\Wmax$, $V$ are those
of the normalized costs; $\lambda>\muinf\lmiss$ reads $\rhoK>\beta$. $R_{\max}$, $\poolM/x_{\min}$, $b'$, $\lambda$,
$\bar z$, $K$, counts and times do not change. Put $b_C=R_{\max}+1/c_{\min}$. The statements are in theorem units;
the proof of Proposition~\ref{A:UI-St4} translates the constants. The same rescaling with a lower bound $\sigma\ge\mulo$ (which becomes
$\mulo/\muhi$) is the normalization of the fixed-rate case.

\begin{lemma}[The truncated rate rule\twin{A:UI-LemT}]\label{A:UI-LemT}
Assume (C), (R), (Hi) and (U$_\infty$), and work in normalized units. For a history $\mathcal E_n$ (after the $n$-th
event, of any process of the construction) let
$\gamma(\mathcal E_n)=\beta$ if the state after the $n$-th event has at least $b'$ outstanding requests, and
$\gamma(\mathcal E_n)=1$ otherwise. With $\sigma_q$ the rates of the server's rule at $(\mathcal E_n,U,r)$, $r\ge0$,
and $\sigma=\sum_q\sigma_q$ at the same arguments, put
\[\sigma''_q=\sigma_q\cdot\min\big(1,\ \gamma(\mathcal E_n)/\sigma\big)\qquad(\min(1,\gamma/0)=1).\]
(i) $\sigma''$ is a measurable, non-negative, non-anticipating rule on every history. Its total is
$\min(\sigma,\gamma(\mathcal E_n))$: at most 1 on every history, and at most $\beta$ on every history whose current
state has at least $b'$ outstanding requests.
(ii) Along the path of $X$ it equals the server's rule: if $\mathcal E_n$ is the history of $X$ after its $n$-th event
and $t\in[t_n,t_{n+1})$, then $\sigma''_q=\sigma_q$ at $(\mathcal E_n,U,t-t_n)$.
(iii) Let $X''$ be built from the same driving data and the same $U$ by the construction with the rate rule $\sigma''$
and the truncated admission rule. Then $X''=X$ event by event, with the same revealed data.
(iv) Every process built by the construction with $\sigma''$, the truncated admission rule and a miss-declaration rule
$\phi$ obeys FCFS without skipping and (Inv) at every event state, so at most $R_{\max}$ of its requests run in any
event state; its total rate is at most 1 at every instant of its path; and every request it admits has work at least
$c_{\min}$.
\end{lemma}
\begin{proof}
(i) The state after the $n$-th event is a measurable function of $\mathcal E_n$ (the paragraph on legal admissions); so
are its number of outstanding requests and $\gamma(\mathcal E_n)$. $\sigma''$ is a composition of measurable maps of
$(\mathcal E_n,U,r)$, it is non-negative, and it depends on these arguments only. Its total is
$\sigma\min(1,\gamma/\sigma)=\min(\sigma,\gamma)$ (both sides are 0 when $\sigma=0$). $\gamma\le1$ always, and
$\gamma=\beta$ when the state has at least $b'$ outstanding requests.

(ii) If $t_n=t_{n+1}$ there is no such $t$. Let $t_n<t_{n+1}$ and $t\in[t_n,t_{n+1})$. By the construction of $X$, the
server's rule at $(\mathcal E_n,U,t-t_n)$ gives the rates of $X$ at $t$, and the state after the $n$-th event is $X(t)$
(``at $t$'', App.~\ref{A:sec-model}). By (Hi), normalized, $\sigma\le1$ there, and if $\outreq(X(t))\ge b'$,
(U$_\infty$) gives $\sigma\le\beta$. So $\sigma\le\gamma(\mathcal E_n)$, and the factor $\min(1,\gamma/\sigma)$ is 1.

(iii) Both processes start from the initial state. Suppose the first $n$ events of $X$ and $X''$ agree, with the same
revealed data, so both have the history $\mathcal E_n$ of $X$. On every earlier interval $[t_m,t_{m+1})$, $m<n$, the two
rules agree by (ii), so every request running after the $n$-th event has received the same service in both and has the
same remaining work $\omega_q$ at $t_n$. The next arrival and the ends of the tool calls in progress are the same in
both. The candidate admission is the same measurable function of $(\mathcal E_n,U)$. If it is legal, the truncated
admission rule keeps it and it is the same in both. If it is illegal, it is not the $(n+1)$-th event of $X$ (every event
of $X$ obeys the rules of Definition~\ref{A:modelK}), so the $(n+1)$-th event of $X$ is another object that precedes it
in the event order, and that object is still the first of the earliest objects once the candidate admission is removed.
The candidate completion of a running request $q$ is the first $s\ge t_n$ with $\int_{t_n}^s\sigma_q=\omega_q$ in $X$,
and with $\sigma''_q$ in $X''$. By (ii) the two integrands agree on $[t_n,t_{n+1})$, so the two integrals agree for
$s\le t_{n+1}$: a completion of $X$ at a time $\le t_{n+1}$ is at the same time in $X''$, and if the completion in $X$
is after $t_{n+1}$, then $\int_{t_n}^{t_{n+1}}\sigma_q<\omega_q$, hence the same for $\sigma''_q$, and it is after
$t_{n+1}$ in $X''$ too. So, apart from an illegal candidate admission (an object of $X$ only, and not the first of its
earliest objects), every candidate object at a time $\le t_{n+1}$ has the same time in both, and every other one is
after $t_{n+1}$ in both. The $(n+1)$-th event, the first of the earliest objects in the tie order
(item~\ref{A:modelK-con}), is the same in both, with the same revealed data. If $X$ has only $n$ events, then
$t_{n+1}=\infty$, the rules agree on $[t_n,\infty)$ and neither process has an $(n+1)$-th event.

(iv) Lemma~\ref{A:T1-TruncAdm}\,(ii) uses only that every admission is a legal candidate admission and the effect on the
pool of arrivals, sends, ends of tool calls, admissions and completions, not the rates; it gives FCFS without skipping
and (Inv) at every event state and, with (H1), at most $R_{\max}$ running requests in each event state. The rate bound
is (i). By (C), a hit has work $c^h_k\ge c_{\min}$ and a miss, declared or not, has work $c^m_k\ge c^h_k\ge c_{\min}$.
\end{proof}

\begin{remark}[The cap $\gamma\equiv1$\twin{A:rem-sigmaprime}]\label{A:rem-sigmaprime}
Under (Hi) alone, (U$_\infty$) holds with $\muinf=\muhi$ for every $b'$, so $\beta=1$ and $\gamma\equiv1$. Then
$\sigma''$ is the truncation $\sigma'_q=\sigma_q\min(1,1/\sigma)$, in theorem units $\sigma_q\min(1,\muhi/\sigma)$. By
Lemma~\ref{A:UI-LemT}\,(i) to (iii) it is bounded on every history, equals the server's rule along the path of $X$, and,
with the truncated admission rule, builds $X$. So (R) and (Hi) give (R$_{\rm loc}$) for $\sigma'$, and the members of $\mathfrak X$ are the processes of
Lemma~\ref{A:UI-LemT}\,(iv) with $\beta=1$.
\end{remark}

\begin{lemma}[Local finiteness\twin{A:LL-FactLF}]\label{A:LL-FactLF}
Under the arrival part of (K$_{\rm fm}$) (whatever the tool times and the server), on every path with $N(t)<\infty$ for
all $t$ (an event of probability one), the number of events at times $\le t$ other than event~0 is at most
\[B+N(t)+I_0+4R(t),\]
\[R(t)=(n(0)+B)K+\textstyle\sum_{l\le N(t)}T_l,\]
for every $t\ge0$, where $n(0)$ is the number of sessions of the initial state and $I_0$ its number of idle items. So
only finitely many events occur in bounded time.
\end{lemma}
\begin{proof}
After event~0 (the initial state), every event is an arrival, a send, an admission, a completion or an eviction.
Arrivals at times $\le t$: at most $B+N(t)$. Every other event at a time $\le t$ concerns a session present at some time
$\le t$: an initial session, a burst session, or a fresh session with label $\le N(t)$. These sessions have at most
$R(t)$ requests. A request is sent at most once, admitted at most once and completed at most once: it runs from its
admission to its completion. This gives at most $3R(t)$ events. An eviction removes an idle item. That item was in the
initial state, or was inserted at a completion, which inserts at most one item. An item leaves the pool at most once.
So there are at most $I_0+R(t)$ evictions. If the event times accumulated at a finite time $t^*$, infinitely many events
would occur at times $\le t^*$, which the count excludes.
\end{proof}

\begin{lemma}[Sessions in tool calls\twin{A:LL-FactTC}]\label{A:LL-FactTC}
On every locally finite path, for every $u\ge0$,
\[n_{\rm tool}(u)=\sum_{c\in\mathcal C}\mathbf 1\{L_c\le u<\Gamma_c\},\]
and only finitely many terms are non-zero. Moreover $\Gamma_c-L_c=Z_c$ for $c\notin\mathcal C_0$ with $L_c<\infty$, and
$L_c=0$, $\Gamma_c=Z_c$ for $c\in\mathcal C_0$.
\end{lemma}
\begin{proof}
A present session $j$ is in a tool call at $u$ if and only if $L_{j,k}\le u<S_{j,k+1}$ for some $k$, where
$S_{j,k+1}=L_{j,k}+Z_{j,k}$ is the send of turn $k+1$. An initial session in its tool call $(j,k_0)$ at time~0 sends turn
$k_0+1$ at $Z_{j,k_0}$, its residual. With the convention for $L_c$ and $\Gamma_c$ (App.~\ref{A:sec-model}) this reads
$L_c\le u<\Gamma_c$ for $c=(j,k)$; in $X(u)$ every event at a time $\le u$ has occurred and none later, so the
condition is read in $X(u)$. A session has at most one $c$ with $L_c\le u<\Gamma_c$: for $k<k'$,
$\Gamma_{j,k}=S_{j,k+1}\le A_{j,k+1}<L_{j,k+1}\le L_{j,k'}$. If $L_c\le u<\Gamma_c$ with $c=(j,k)$, then $k<T_j$ and $j$
is present at $u$: its final completion $L_{j,T_j}$ comes after the send $S_{j,k+1}=\Gamma_c>u$. So $c\mapsto j$ is a
bijection from $\{c:L_c\le u<\Gamma_c\}$ onto the sessions in a tool call at $u$. The $c$ with $L_c\le u$ are the initial
tool calls and those started at the finitely many completions at times $\le u$ (Lemma~\ref{A:LL-FactLF}).
\end{proof}
A zero tool time gives $L_c=\Gamma_c$, and the indicator is 0: in $X(L_c)$ both the completion and the send have
occurred.

\begin{lemma}[Completions in a window\twin{A:UI-LemC}]\label{A:UI-LemC}
Work in normalized units. Let $Y$ be $X$ (under (Hi)), or a process as in Lemma~\ref{A:UI-LemT}\,(iv). On every path
of $Y$, for every $a\ge0$ and $\ell>0$, at most $R_{\max}+\ell/c_{\min}$ requests complete in $(a,a+\ell]$; in
particular at most $b_C$ in a window of length~1.
\end{lemma}
\begin{proof}
A request completing in $(a,a+\ell]$ either runs in $Y(a)$, and there are at most $R_{\max}$ such requests (for $Y=X$
by (Inv) and (H1); otherwise by Lemma~\ref{A:UI-LemT}\,(iv)), or it is admitted at a time $>a$ and then receives its
whole work, at least $c_{\min}$, inside the window. The total service delivered in the window is at most $\ell$ (total
rate at most 1 along the path: (Hi) for $X$, Lemma~\ref{A:UI-LemT}\,(iv) otherwise).
\end{proof}

\begin{lemma}[Completions from time 0\twin{A:FM-LemC0}]\label{A:FM-LemC0}
Work in normalized units. Let $Y$ be $X$ (under (Hi)) or a member of $\mathfrak X$. Under $\sigma\le1$, on every path of
$Y$, for every $\ell\ge0$ at most $R_{\max}+\ell/c_{\min}$ requests complete at times in $[0,\ell]$. In particular at
most $b_C$ complete in $[0,\ell]$ for $\ell\le1$, and, with Lemma~\ref{A:UI-LemC}, at most $b_C$ in $(a,a+1]$ for every
$a\ge0$. In theorem units ($\sigma\le\muhi$) the bounds of this lemma and of Lemma~\ref{A:UI-LemC} read
$R_{\max}+\muhi\ell/c_{\min}$.
\end{lemma}
\begin{proof}
A request completing in $[0,\ell]$ either runs in the initial state (event~0), and there are at most $R_{\max}$ of these
by (Inv) and (H1) (the initial state is a state of $X$, and the same state for a member of $\mathfrak X$; (Inv) holds in
it by item~\ref{A:modelK-init}), or it is admitted at a time $\ge0$ after event~0 and then receives its whole work, at
least $c_{\min}$ by (C), during $[0,\ell]$, in which at most $\ell$ units of service are delivered ($\sigma\le1$). In
theorem units, apply these bounds to the normalized costs (Lemma~\ref{A:UI-Lem0p}).
\end{proof}

\begin{lemma}[A martingale strong law\twin{A:TS-LemM}]\label{A:TS-LemM}
Let $(\mathcal G_j)_{j\ge0}$ be a filtration, and let $\xi_j$, $j\ge0$, be random variables with $\xi_j$
$\mathcal G_{j+1}$-measurable and $E[\xi_j^2\mid\mathcal G_j]\le c$ for a constant $c$. Then
$\frac1J\sum_{j<J}\big(\xi_j-E[\xi_j\mid\mathcal G_j]\big)\to0$ almost surely as $J\to\infty$.
\end{lemma}
\begin{proof}
Since $E[\xi_j^2]\le c$, the conditional expectations exist. Put $d_j=\xi_j-E[\xi_j\mid\mathcal G_j]$. It is
$\mathcal G_{j+1}$-measurable, $E[d_j\mid\mathcal G_j]=0$, and $E[d_j^2\mid\mathcal G_j]\le E[\xi_j^2\mid\mathcal
G_j]\le c$. So $Y_J=\sum_{j<J}d_j/(j+1)$ is a $(\mathcal G_J)$-martingale with orthogonal increments, and
$E[Y_J^2]=\sum_{j<J}E[d_j^2]/(j+1)^2\le c\pi^2/6$. An $L^2$-bounded martingale converges almost surely, and Kronecker's
lemma gives $\frac1J\sum_{j<J}d_j\to0$ \citep[see][Ch.~12]{williams1991probability}.
\end{proof}

\paragraph{Replacing finitely many tool times.}
Fix a finite set $\Gamma=\{c_1,\dots,c_n\}\subset\mathcal C$ of distinct indices and a process $Y$, $X$ or a member of
$\mathfrak X_0$. Let $Y'$ be the process built by the same rules from the same data and the same $U$, with
$Z_{c_1},\dots,Z_{c_n}$ replaced by $+\infty$. Write $L_i,\Gamma_i$ for $L_{c_i},\Gamma_{c_i}$ in $Y$ and $L'_i$ for the
start of $c_i$ in $Y'$ ($+\infty$ if it does not start). Fix a deterministic $t\ge0$ and let $O=\bigcap_i\{\Gamma_i>t\}$.

\begin{lemma}[Finite replacement\twin{A:T1-LemG}]\label{A:T1-LemG}
(i) As long as none of the first $m$ events of $Y$ is the end of some $c_i$, the first $m$ events of $Y$ and $Y'$
coincide, with the same revealed data.
(ii) $O=\bigcap_i\{L'_i+Z_{c_i}>t\}$. On $O$ the paths of $Y$ and $Y'$ up to $t$ coincide, $\{L_i\le t\}=\{L'_i\le t\}$,
and $L_i=L'_i$ on $\{L_i\le t\}$.
(iii) Assume $\Gamma\cap\mathcal C_0=\emptyset$ (under (K), any $\Gamma$). For $\ell\ge0$ let
$\mathcal K_\ell$ be the $\sigma$-algebra generated by the Poisson epochs in $[0,t]$; $T_1,\dots,T_\ell$ and the burst
and initial turn counts; all size vectors; $U$; and the $Z_{j,k}$ with $j$ initial, burst, or fresh with label
$\le\ell$, $k\le K$, $(j,k)\notin\Gamma$. Then $\{N(t)=\ell\}\in\mathcal K_\ell$, and on $\{N(t)=\ell\}$ the path of
$Y'$ up to $t$ is a $\mathcal K_\ell$-measurable function. Moreover $\mathcal K_\ell$, the vector $(Z_{c_i})_{i\le n}$
and the pair (Poisson process on $(t,\infty)$, $(T_{\ell+i})_{i\ge1}$) are mutually independent; the vector has law
$P_Z^{\otimes n}$; and the pair has, after the shift by $-t$, the law of $\Pi$.
\end{lemma}
\begin{proof}
(i) Induction on $m$ as in the proof of Lemma~\ref{A:ST-N}. For $m=0$ both start from the initial state. If the
histories agree after $m$ events, the candidates agree (the same measurable function of $\mathcal E_m$ and $U$, the
rule being the same for $Y$ and $Y'$), the next arrivals agree, and the tool calls in progress agree with the same end
times, except that the end of a started $c_i$ is $L_i+Z_{c_i}$ in $Y$ and $+\infty$ in $Y'$ (for an initial $c_i$:
$Z_{c_i}$ and $+\infty$). If the $(m+1)$-th event of $Y$ is not the end of some $c_i$, it is the earliest (after the tie
rule) among objects whose times agree in $Y$ and $Y'$, while in $Y'$ the ends of the $c_i$ are at $+\infty$; so it is
also the $(m+1)$-th event of $Y'$ and reveals the same data.

(ii) Let $\omega\in\bigcap_i\{L'_i+Z_{c_i}>t\}$. Consider the first event of $Y$ that is the end of some $c_i$, if any.
Before it, the processes agree by (i), so $c_i$ started in $Y$ at $L'_i$ (the same completion event, or time~0 for an
initial $c_i$, where $L'_i=0$), and this end is at $L'_i+Z_{c_i}>t$. So every event of $Y$ at a time $\le t$ precedes
it, the paths agree up to $t$, every $c_i$ that started by $t$ started at the same time in both, and none has ended by
$t$ in $Y$: $\omega\in O$. Conversely let $\omega\in O$. No end of a $c_i$ in $Y$ is at a time $\le t$, so by (i) the
paths agree up to $t$; a start at a time $\le t$ is an event of both paths up to $t$, so $\{L_i\le t\}=\{L'_i\le t\}$
and $L_i=L'_i$ there; if $L_i\le t$ then $L'_i+Z_{c_i}=\Gamma_i>t$, and if $L_i>t$ then $L'_i>t$; so
$\omega\in\bigcap_i\{L'_i+Z_{c_i}>t\}$.

(iii) By the second clause of Lemma~\ref{A:ST-N} and by Lemma~\ref{A:T1-PathMeas}\,(b), applied to $Y'$, the events at
times $\le t$ depend on the arrivals only through the epochs $\le t$ and the data revealed at them. On $\{N(t)=\ell\}$
the sessions arrived by $t$ are the initial ones, the bursts with times $\le t$ and the fresh labels $1,\dots,\ell$;
the data revealed by $t$ are their turn counts and sizes, $U$, and the tool times of tool calls that ended by $t$, of
these sessions. No $Z_{c_i}$ is among them (in $Y'$ the $c_i$ never end). All of these are $\mathcal K_\ell$-measurable,
and so is $\{N(t)=\ell\}$ (a function of the epochs in $[0,t]$). For the independence, let $\mathfrak G_1=\mathcal
K_\ell$, $\mathfrak G_2=\sigma(Z_{c_1},\dots,Z_{c_n})$ and $\mathfrak G_3=\sigma$(Poisson epochs in $(t,\infty)$;
$T_{\ell+1},T_{\ell+2},\dots$). They are generated by disjoint coordinates of the five families of
item~\ref{A:modelK-ind}. Inside the epoch family, the epochs in $[0,t]$ and in $(t,\infty)$ are independent
(independent increments). Inside the turn-count family all coordinates are independent (the fresh ones i.i.d., the
burst and initial ones given). Inside the tool-time family, item~\ref{A:modelK-tool} makes the $Z_c$,
$c\notin\mathcal C_0$, i.i.d.\ with law $P_Z$ and independent of the initial residual vector; since every
$c_i\notin\mathcal C_0$, the vector $(Z_{c_i})_i$ has law $P_Z^{\otimes n}$ and is independent of the tool-time
coordinates in $\mathfrak G_1$ (under (K) all tool times, initial residuals included, are i.i.d., and the same holds for
any $\Gamma$). Hence $\mathfrak G_1,\mathfrak G_2,\mathfrak G_3$ are independent, and the shifted configuration built
from $\mathfrak G_3$ has the law of $\Pi$ by the stationarity of Poisson increments.
\end{proof}

\begin{lemma}[A start time does not depend on the tool time that starts there\twin{A:FM-LemS}]\label{A:FM-LemS}
Let $Y$ be $X$ under (Hi), or a member of $\mathfrak X$; let $c=(j,k)\in\mathcal C\setminus\mathcal C_0$, and let $Y'$ be
built from the same data and $U$ with $Z_c$ replaced by $+\infty$ (Lemma~\ref{A:T1-LemG} with $\Gamma=\{c\}$). Then
$L_c=L'_c$ on every path, and $L_c$ is measurable with respect to $\mathcal K^c=\sigma(\text{all driving data other
than }Z_c;\ U)$.
\end{lemma}
\begin{proof}
$c\notin\mathcal C_0$, so $c$ starts, if at all, at the completion event of request $(j,k)$ with $k<T_j$, and its end
(the send of $(j,k+1)$) is an event that can occur only after $c$ is in progress, hence after its start event. If $c$
starts in $Y$ at its $m_c$-th event, none of the first $m_c$ events of $Y$ is the end of $c$, so by
Lemma~\ref{A:T1-LemG}\,(i) the first $m_c$ events of $Y$ and $Y'$ coincide and $c$ starts in $Y'$ at the same event, at
the same time. If $c$ does not start in $Y$, no event of $Y$ is the end of $c$, so by Lemma~\ref{A:T1-LemG}\,(i) all
events of $Y$ and $Y'$ coincide and $c$ does not start in $Y'$. So $L_c=L'_c$. The path of $Y'$ is a measurable function
of its driving data and $U$ (Lemma~\ref{A:T1-PathMeas}\,(a)), and in $Y'$ the coordinate $Z_c$ is the constant $+\infty$;
so $L'_c$ is $\mathcal K^c$-measurable.
\end{proof}

\paragraph{Residuals at deterministic times, for any law of finite mean.}
For $c\in\mathcal C$ and $t\ge0$, $c$ is \emph{in progress} at $t$ on $\{L_c\le t<\Gamma_c\}$, \emph{not started} on
$\{L_c>t\}$ (this includes ``never starts'', $L_c=\infty$), and \emph{ended} on $\{\Gamma_c\le t\}$; the three events
partition $\Omega$. For $c\notin\mathcal C_0$ in progress at $t$, its \emph{age} at $t$ is $t-L_c$. For $\theta\ge0$
with $\bar G_>(\theta)>0$, $\nu_\theta$ is the law of $Z-\theta$ given $Z>\theta$:
$\nu_\theta(D)=P(Z-\theta\in D,\ Z>\theta)/\bar G_>(\theta)$; if $\bar G_>(\theta)=0$, put $\nu_\theta=\delta_0$ (a
convention that never matters, Lemma~\ref{A:LF-Lem6}). For a Borel $g\ge0$ write $\nu_\theta(g)=\int g\,d\nu_\theta$
and $P_Z(g)=E[g(Z)]$. For every $\theta\ge0$ and every bounded Borel $g$,
\begin{equation}\label{A:LF-11}
\bar G_>(\theta)\,\nu_\theta(g)=E\big[g(Z-\theta)\mathbf 1\{Z>\theta\}\big],
\end{equation}
by definition when $\bar G_>(\theta)>0$, and because both sides are 0 when $\bar G_>(\theta)=0$. The map
$\theta\mapsto\nu_\theta(g)$ is Borel: $\theta\mapsto E[g(Z-\theta)\mathbf 1\{Z>\theta\}]$ is Borel by Fubini, and so
is $\bar G_>$.

\begin{lemma}[The conditional law at a deterministic time\twin{A:LF-Lem6}]\label{A:LF-Lem6}
Assume (K$_{\rm fm}$) and (R$_{\rm loc}$), so that $X\in\mathfrak X_0$. Fix a deterministic $t\ge0$.
\begin{enumerate}[label=(\alph*), ref=\thetheorem(\alph*), leftmargin=*, itemsep=1pt]
\item\label{A:LF-Lem6a} Let $n\ge0$ and let $c_1,\dots,c_n\in\mathcal C\setminus\mathcal C_0$ be distinct deterministic
indices. For each $i$ let $s_i\in\{{\rm ip},{\rm ns},{\rm end}\}$ be the status of $c_i$ at $t$ (in progress, not
started, ended), and $a_i=t-L_{c_i}$ on $\{s_i={\rm ip}\}$. Then $\{s_i={\rm ip}\},\{s_i={\rm ns}\}\in\mathcal F_t$, and
$a_i\mathbf 1\{s_i={\rm ip}\}$ is $\mathcal F_t$-measurable. For every $\mathcal E\in\mathcal F_t$, all Borel
$g_1,\dots,g_n:[0,\infty)\to[0,1]$ and every bounded measurable function $f$ of a marked configuration,
\begin{multline}\label{A:LF-61}
E\Big[\mathbf 1_{\mathcal E}\prod_{i=1}^n\mathbf 1\{s_i\ne{\rm end}\}\,g_i\big(R_{c_i}(t)\big)\,f(\Pi_t)\Big]\\
=E\Big[\mathbf 1_{\mathcal E}\prod_{i=1}^n\kappa_i\Big]\,E[f(\Pi)],
\end{multline}
where $\kappa_i=\nu_{a_i}(g_i)$ on $\{s_i={\rm ip}\}$, $\kappa_i=P_Z(g_i)$ on $\{s_i={\rm ns}\}$, and $\kappa_i=0$ on
$\{s_i={\rm end}\}$. With $n=0$: $E[\mathbf 1_{\mathcal E}f(\Pi_t)]=P(\mathcal E)E[f(\Pi)]$.
\item\label{A:LF-Lem6b} Let $\Lambda$ be an $\mathcal F_t$-measurable random finite list of distinct indices of
$\mathcal C$ (a random element of the countable set of finite sequences of indices). Let $g:[0,\infty)\to[0,1]$ be Borel,
$f$ as in (a), and $\mathcal E\in\mathcal F_t$ with $\mathcal E\subseteq\{$every entry of $\Lambda$ is in
$\mathcal C\setminus\mathcal C_0$ and is not ended at $t\}$. Then
\begin{multline*}
E\Big[\mathbf 1_{\mathcal E}\prod_{c\in\Lambda}g\big(R_c(t)\big)\,f(\Pi_t)\Big]\\
=E\Big[\mathbf 1_{\mathcal E}\prod_{c\in\Lambda}\kappa_c\Big]\,E[f(\Pi)],
\end{multline*}
with $\kappa_c=\nu_{t-L_c}(g)$ if $c$ is in progress at $t$ and $\kappa_c=P_Z(g)$ if $c$ has not started.
\end{enumerate}
\end{lemma}
\begin{proof}
Hypotheses used: (K$_{\rm fm}$) for the independence and the laws of item~\ref{A:modelK-ind} and
item~\ref{A:modelK-tool} (the finite mean of $P_Z$ is not used); (R$_{\rm loc}$) only so that the construction of
item~\ref{A:modelK-con} is defined on every history, also on the histories of the modified processes below; and
$c_i\notin\mathcal C_0$. Paths are locally finite outside a null set (Lemma~\ref{A:LL-FactLF}, which uses neither the
tool times nor the server, so it holds for the modified processes too); we work on locally finite paths, and since
$(\mathcal F_t)$ is completed this changes no statement below. Write $c_i=(j_i,k_i)$.

(a) \emph{Measurability.} $c_i\notin\mathcal C_0$ starts, if at all, at the completion of $(j_i,k_i)$ when
$k_i<T_{j_i}$, and ends at the send of $(j_i,k_i+1)$. Whether $j_i$ has arrived by $t$ is read from the epochs $\le t$
(fresh) or is deterministic (burst or initial); if it has, $T_{j_i}$ is revealed by $t$ and both events are events of
the path up to $t$. So $\{s_i={\rm ns}\}$, $\{s_i={\rm end}\}$, hence $\{s_i={\rm ip}\}$, lie in $\mathcal F_t$, and on
$\{s_i={\rm ip}\}$ $L_{c_i}$ is the time of an event of the path up to $t$. With the Borel maps
$\theta\mapsto\nu_\theta(g_i)$, each $\kappa_i$ is $\mathcal F_t$-measurable.

\emph{Step 1 (freezing the $n$ tool calls).} Let $Y'$ be built by item~\ref{A:modelK-con} from the same data and $U$
with $Z_{c_1},\dots,Z_{c_n}$ replaced by $+\infty$; let $L'_i$ be the start of $c_i$ in $Y'$ ($+\infty$ if none),
$\varepsilon_i=\mathbf 1\{L'_i\le t\}$, $\theta_i=(t-L'_i)^+$, and $O=\bigcap_i\{\Gamma_{c_i}>t\}$. By induction on
$m$: if none of the first $m$ events of $X$ is the end of some $c_i$, the first $m$ events of $X$ and $Y'$ coincide with
the same revealed data. Indeed, if the histories agree after $m$ events, the candidates agree (the same function of
$(\mathcal E_m,U)$), and so do the next arrival and the ends of the tool calls in progress, except that a started $c_i$
ends at $L_{c_i}+Z_{c_i}$ in $X$ and never in $Y'$; if the $(m+1)$-th event of $X$ is not such an end, it is the first
object of $X$ in the event order, the objects of $Y'$ are those of $X$ with some ends moved to $+\infty$, so it is also
the $(m+1)$-th event of $Y'$; it reveals no $Z_{c_i}$. Let $\bar m$ be the number of events of $X$ at times $\le t$. If
none of them is the end of some $c_i$, the events of $X$ and $Y'$ at times $\le t$ coincide: the first $\bar m$ agree,
after them every object of $X$ (candidate, next arrival, tool-call ends) is at a time $>t$, and the objects of $Y'$ at
that step are those of $X$ with at most some ends moved to $+\infty$. This hypothesis holds on $O$; it also holds on
$O'=\bigcap_i\{L'_i+Z_{c_i}>t\}$, since if the first end of some $c_i$ in $X$ were at a time $\le t$, the events before
it agree, so $c_i$ started at $L'_i$ and ends at $L'_i+Z_{c_i}>t$. On either event the paths up to $t$ agree, so
$L_{c_i}\le t$ iff $L'_i\le t$, with $L_{c_i}=L'_i$ there and $\Gamma_{c_i}=L'_i+Z_{c_i}$. Hence $O=O'$; on $O$ the paths of $X$ and $Y'$ up to
$t$ coincide, $\{L_{c_i}\le t\}=\{L'_i\le t\}$, $L_{c_i}=L'_i$ there, so $s_i={\rm ip}$ iff $\varepsilon_i=1$, with
$a_i=\theta_i$ and $R_{c_i}(t)=Z_{c_i}-\theta_i$, and $s_i={\rm ns}$ iff $\varepsilon_i=0$, with $R_{c_i}(t)=Z_{c_i}$.
Finally, as $Z_{c_i}\ge0$, $O=\bigcap_i\tilde O_i$ with $\tilde O_i=\{\varepsilon_i=1,\ Z_{c_i}>\theta_i\}\cup
\{\varepsilon_i=0\}$.

\emph{Step 2 (what the frozen path depends on).} Fix $\ell\ge0$. Let $\mathcal K_\ell$ be generated by the Poisson
epochs in $[0,t]$; $T_1,\dots,T_\ell$ and the burst and initial turn counts; all size vectors; $U$; and every $Z_c$,
$c\notin\{c_1,\dots,c_n\}$, of an initial or burst session or of a fresh one with label $\le\ell$. Let $Y''$ be built
like $Y'$ with every arrival after $t$ deleted. By the induction of Step~1, with ``an arrival after $t$'' in place of
``the end of some $c_i$'', $Y'$ and $Y''$ have the same events at times $\le t$ (such an arrival is never an event at
a time $\le t$, and deleting objects at times $>t$ does not change an earliest object at a time $\le t$). Each event of
$Y''$ (time, kind, session, revealed data) is a measurable function of the history before it, $U$ and the data: the
candidate by item~\ref{A:modelK-con}, the next arrival and the next tool-call end as minima of data, the choice among
equal times by a fixed order; so the path of $Y''$ is a measurable function of its inputs, a countable composition. On
$\{N(t)=\ell\}$ these inputs are $\mathcal K_\ell$-measurable: the fresh sessions of $Y''$ are those with labels
$1,\dots,\ell$, and its only tool times are those of its sessions, with $Z_{c_i}=+\infty$. Let $Y''_\ell$ be built in the same way from the data of $\mathcal K_\ell$ alone (the fresh arrivals at the first
$\ell$ epochs, if these are $\le t$); $Y''_\ell=Y''$ on $\{N(t)=\ell\}$, and $Y''_\ell$ is
$\mathcal K_\ell$-measurable. Hence $\{N(t)=\ell\}\in
\mathcal K_\ell$, and on it the path of $Y'$ up to $t$, and so $(\varepsilon_i,\theta_i)_i$, equal
$\mathcal K_\ell$-measurable random elements. (If $j_i$ is fresh with $j_i>\ell$, $\varepsilon_i=0$.) Let $\mathfrak
G_3$ be generated by the Poisson epochs in $(t,\infty)$ and $T_{\ell+1},T_{\ell+2},\dots$. The three
$\sigma$-algebras $\mathcal K_\ell$, $\sigma(Z_{c_1},\dots,Z_{c_n})$, $\mathfrak G_3$ are independent: they use disjoint
coordinates of the five independent families of item~\ref{A:modelK-ind}, Poisson epochs in $[0,t]$ and $(t,\infty)$ are
independent, the fresh turn counts are i.i.d., and by item~\ref{A:modelK-tool} the $Z_c$, $c\notin\mathcal C_0$, are
i.i.d.\ $P_Z$ and independent of the initial residuals. So $(Z_{c_i})_i$ has law $P_Z^{\otimes n}$, and the shifted
marked configuration $\Pi^{(\ell)}$ built from $\mathfrak G_3$ has the law of $\Pi$; on $\{N(t)=\ell\}$,
$\Pi_t=\Pi^{(\ell)}$, since the $i$-th arrival after $t$ has label $\ell+i$.

\emph{Step 3 (reduction of $\mathcal E$).} Put $Q_\ell=O\cap\{N(t)=\ell\}$. The class of $\mathcal E\in\mathcal F$
for which some $\mathcal B\in\mathcal K_\ell$ has $P((\mathcal E\,\triangle\,\mathcal B)\cap Q_\ell)=0$ is a
$\sigma$-algebra ($\mathcal E^c\triangle\mathcal B^c=\mathcal E\triangle\mathcal B$, $\bigcup_r\mathcal E_r\triangle
\bigcup_r\mathcal B_r\subseteq\bigcup_r(\mathcal E_r\triangle\mathcal B_r)$) that contains the null sets
($\mathcal B=\emptyset$). It contains the generators of $\mathcal F_t$: each is $\{W\in\Delta\}$ for a random element
$W$ (an epoch $\le t$, a turn count or size vector of a session arrived by $t$, $U$, the path of $X$ up to $t$) which on
$Q_\ell$ equals a $\mathcal K_\ell$-measurable $W'$ (Step~2, and Step~1 for the path); take $\mathcal B=\{W'\in
\Delta\}$. So for $\mathcal E\in\mathcal F_t$ there is $\mathcal B\in\mathcal K_\ell$ with this property; put
$\mathcal B_\ell=\mathcal B\cap\{N(t)=\ell\}\in\mathcal K_\ell$.

\emph{Step 4 (computation).} Let $h_i=\varepsilon_i\mathbf 1\{Z_{c_i}>\theta_i\}g_i(Z_{c_i}-\theta_i)+(1-\varepsilon_i)
g_i(Z_{c_i})$ and $\eta_i=\varepsilon_i\mathbf 1\{Z_{c_i}>\theta_i\}\nu_{\theta_i}(g_i)+(1-\varepsilon_i)P_Z(g_i)$;
both vanish off $\tilde O_i$. Since $\prod_i\mathbf 1\{s_i\ne{\rm end}\}=\mathbf 1_O$ and $\kappa_i=0$ on
$\{s_i={\rm end}\}$, Steps~1 to 3 give, almost surely,
\begin{gather*}
\mathbf 1_{\mathcal E\cap\{N(t)=\ell\}}\prod_i\mathbf 1\{s_i\ne{\rm end}\}g_i(R_{c_i}(t))f(\Pi_t)\\
=\mathbf 1_{\mathcal B_\ell}\prod_ih_i\,f(\Pi^{(\ell)}),\\
\mathbf 1_{\mathcal E\cap\{N(t)=\ell\}}\prod_i\kappa_i=\mathbf 1_{\mathcal B_\ell}\prod_i\eta_i.
\end{gather*}
Each $h_i$, $\eta_i$ is a bounded Borel function of $(\varepsilon_i,\theta_i)$, $\mathcal K_\ell$-measurable on
$\{N(t)=\ell\}\supseteq\mathcal B_\ell$, and of $Z_{c_i}$. By the independence of Step~2 and Fubini, integrating out
$(Z_{c_i})_i$ and $\Pi^{(\ell)}$, and using \eqref{A:LF-11} and $P(Z>\theta)=\bar G_>(\theta)$,
\begin{multline*}
E\Big[\mathbf 1_{\mathcal B_\ell}\prod_ih_if(\Pi^{(\ell)})\Big]=E\Big[\mathbf 1_{\mathcal B_\ell}\prod_i\hat\eta_i\Big]
E[f(\Pi)]\\
=E\Big[\mathbf 1_{\mathcal B_\ell}\prod_i\eta_i\Big]E[f(\Pi)],
\end{multline*}
with $\hat\eta_i=\varepsilon_i\bar G_>(\theta_i)\nu_{\theta_i}(g_i)+(1-\varepsilon_i)P_Z(g_i)$ (the value of
$\nu_\theta$ where $\bar G_>(\theta)=0$ enters only multiplied by 0). Summing over $\ell\ge0$ (dominated convergence,
all integrands bounded by $\sup|f|$) gives \eqref{A:LF-61}; with $n=0$ it reads $E[\mathbf 1_{\mathcal E}f(\Pi_t)]=
P(\mathcal E)E[f(\Pi)]$.

(b) For each value $\mathbf c=(c_1,\dots,c_n)$ of $\Lambda$, $\{\Lambda=\mathbf c\}\in\mathcal F_t$. If some
$c_i\in\mathcal C_0$, then $\mathcal E\cap\{\Lambda=\mathbf c\}=\emptyset$; otherwise apply (a) to $\mathcal E\cap
\{\Lambda=\mathbf c\}$ with $g_i=g$, on which every $\mathbf 1\{s_i\ne{\rm end}\}=1$. Sum over the countably many values
(dominated convergence).
\end{proof}

\begin{lemma}[From deterministic times to stopping times\twin{A:LF-Lem7}]\label{A:LF-Lem7}
Lower bounds pass from deterministic times to stopping times:
\begin{enumerate}[label=(\alph*), ref=\thetheorem(\alph*), leftmargin=*, itemsep=1pt]
\item\label{A:LF-Lem7a} Let $\tau$ be an $(\mathcal F_t)$-stopping time, and on $\{\tau<\infty\}$ let
$\tau_m=2^{-m}\lceil2^m\tau\rceil$, $m\ge1$. Let $\mathcal G\in\mathcal F_\tau$ with
$\mathcal G\subseteq\{\tau<\infty\}$, let $Q$ be an event and $\delta\ge0$. Suppose that for every $m\ge1$ and every
$d\in2^{-m}\mathbb Z_{\ge0}$ there are $\mathcal G'_{m,d}\in\mathcal F_d$ and an event $Q'_{m,d}$ with
\begin{equation}\label{A:LF-71}
P\big(\mathcal E'\cap\mathcal G'_{m,d}\cap Q'_{m,d}\big)\ge\delta\,P\big(\mathcal E'\cap\mathcal G'_{m,d}\big)
\end{equation}
for every $\mathcal E'\in\mathcal F_d$, and that there are events $D_m$ with $\mathbf 1_{D_m}\to1$ almost surely on
$\mathcal G$ such that, for every $m$ and $d$, up to $P$-null sets,
\begin{equation}\label{A:LF-72}
\begin{gathered}
\mathcal G\cap D_m\cap\{\tau_m=d\}\subseteq\mathcal G'_{m,d},\\
\mathcal G\cap D_m\cap\{\tau_m=d\}\cap Q'_{m,d}\subseteq Q.
\end{gathered}
\end{equation}
Then $P(Q\mid\mathcal F_\tau)\ge\delta$ almost surely on $\mathcal G$.
\item\label{A:LF-Lem7b} Under the hypotheses of Lemma~\ref{A:LF-Lem6}, with $(\mathcal F_t)$ the filtration of
item~\ref{A:modelK-ind}: for every stopping time $\tau$ and every $y\ge0$, almost surely on $\{\tau<\infty\}$,
$P(\Pi_\tau\text{ has no epoch in }(0,y]\mid\mathcal F_\tau)\ge e^{-\lambda y}$.
\end{enumerate}
\end{lemma}
\begin{proof}
The inclusions~\eqref{A:LF-72} are used only inside probabilities, so null sets do not matter; their checks where the
lemma is applied use facts that hold on locally finite paths (every Poisson epoch is an event of $X$; $X(d)=X(\tau)$ when
no event lies in $(\tau,d]$).

(a) Fix $\mathcal E\in\mathcal F_\tau$ with $\mathcal E\subseteq\mathcal G$. For each $d$, $\mathcal E\cap\{\tau_m=d\}=
(\mathcal E\cap\{\tau\le d\})\cap\{\tau>d-2^{-m}\}\in\mathcal F_d$, because $\mathcal E\cap\{\tau\le d\}\in\mathcal F_d$
and $\{\tau>d-2^{-m}\}\in\mathcal F_{d-2^{-m}}\subseteq\mathcal F_d$. Put $\mathcal G'_m=\bigcup_d(\{\tau_m=d\}\cap
\mathcal G'_{m,d})$ and $Q'_m=\bigcup_d(\{\tau_m=d\}\cap Q'_{m,d})$. Apply~\eqref{A:LF-71} with $\mathcal E'=\mathcal
E\cap\{\tau_m=d\}$ and sum over the countably many $d$; since $\mathcal E\subseteq\{\tau<\infty\}$ and the events
$\{\tau_m=d\}$ are disjoint,
\[P(\mathcal E\cap\mathcal G'_m\cap Q'_m)\ge\delta\,P(\mathcal E\cap\mathcal G'_m).\]
By~\eqref{A:LF-72}, $\mathcal E\cap D_m\subseteq\mathcal G'_m$ and $\mathcal E\cap D_m\cap Q'_m\subseteq Q$, up to null
sets. Hence
\begin{align*}
P(\mathcal E\cap Q)&\ge P(\mathcal E\cap D_m\cap\mathcal G'_m\cap Q'_m)\\
&\ge P(\mathcal E\cap\mathcal G'_m\cap Q'_m)-P(\mathcal E\setminus D_m)\\
&\ge\delta P(\mathcal E\cap\mathcal G'_m)-P(\mathcal E\setminus D_m)\\
&\ge\delta P(\mathcal E)-(1+\delta)P(\mathcal E\setminus D_m).
\end{align*}
As $m\to\infty$, $P(\mathcal E\setminus D_m)\le P(\mathcal G\setminus D_m)\to0$ by dominated convergence. So
$P(\mathcal E\cap Q)\ge\delta P(\mathcal E)$ for every $\mathcal E\in\mathcal F_\tau$ with $\mathcal E\subseteq\mathcal
G$. Applied to $\mathcal E\cap\mathcal G$ for an arbitrary $\mathcal E\in\mathcal F_\tau$, this gives
$E[\mathbf 1_{\mathcal E}\mathbf 1_{\mathcal G}P(Q\mid\mathcal F_\tau)]\ge\delta E[\mathbf 1_{\mathcal E}\mathbf
1_{\mathcal G}]$ for all $\mathcal E\in\mathcal F_\tau$, that is $\mathbf 1_{\mathcal G}P(Q\mid\mathcal F_\tau)\ge
\delta\mathbf 1_{\mathcal G}$ almost surely.

(b) Apply (a) with $\mathcal G=\{\tau<\infty\}$, $\mathcal G'_{m,d}=\Omega$, $Q'_{m,d}=\{\Pi_d$ has no epoch in
$(0,y]\}$, $Q=\{\Pi_\tau$ has no epoch in $(0,y]\}$, $\delta=e^{-\lambda y}$ and $D_m=\{\tau<\infty$, no Poisson epoch in
$(\tau,\tau_m]\}$. \eqref{A:LF-71} holds with equality by Lemma~\ref{A:LF-Lem6a} with $n=0$. On $D_m\cap\{\tau_m=d\}$
there is no epoch in $(\tau,d]$, and $Q'_{m,d}$ says there is none in $(d,d+y]$; so there is none in
$(\tau,d+y]\supseteq(\tau,\tau+y]$, which is $Q$. By local finiteness (finitely many epochs in $(\tau,\tau+1]$),
$\mathbf 1_{D_m}\to1$ on $\{\tau<\infty\}$.
\end{proof}

\begin{lemma}[Poisson arrivals after a stopping time\twin{A:ST-A0p}]\label{A:ST-A0p}
Assume (K$_{\rm fm}$), and let $(\mathcal F_t)$ be the filtration of item~\ref{A:modelK-ind}.
(i) For every $(\mathcal F_t)$-stopping time $\tau$, on $\{\tau<\infty\}$, the Poisson epochs after $\tau$ shifted by
$-\tau$, together with the turn counts of those sessions in order, are independent of $\mathcal F_\tau$ and have the
law of $\Pi$.
\end{lemma}
\begin{proof}
Deterministic $t$ first. By Lemmas~\ref{A:ST-N} and \ref{A:T1-PathMeas}\,(b), the path up to $t$ is a function of the
epochs $\le t$, of the turn counts and sizes of the sessions arrived by $t$ (burst and initial ones included), of $U$ and
of the tool times. For $\mathcal E\in\mathcal F_t$, $\mathcal E\cap\{N(t)=n\}$ lies in $\sigma$(epochs $\le t$,
$T_1,\dots,T_n$, burst and initial turn counts, sizes, $U$, tool times), which is independent of (epochs after $t$,
$T_{n+1},T_{n+2},\dots$) by independent Poisson increments and item~\ref{A:modelK-ind}. Summing over $n$ gives the claim
at $t$. For a stopping time, let $\tau_m=2^{-m}\lceil2^m\tau\rceil$; for $\mathcal E\in\mathcal F_\tau$ and a dyadic $d$,
$\mathcal E\cap\{\tau_m=d\}\in\mathcal F_d$, so
\[E[\mathbf 1_{\mathcal E}\mathbf 1\{\tau<\infty\}f(\Pi_{\tau_m})]=P(\mathcal E\cap\{\tau<\infty\})\,E f(\Pi)\]
for every bounded $f$ that is continuous in the first $J$ shifted epochs and depends on the first $J$ marks. As
$m\to\infty$, $\tau_m\downarrow\tau$; no epoch lies in $(\tau,\tau_m]$ for $m$ large (local finiteness), so the first $J$
epochs after $\tau_m$ are those after $\tau$, their shifted values converge, and the marks agree. Dominated convergence
gives the identity at $\tau$. Such $f$ determine the law.
\end{proof}

\begin{remark}[Stated without proof\twin{A:G0}]\label{A:G0}
Two kinds of routine step are used in the proofs of App.~\ref{app:model}. The first is stated and not written out line
by line; the second is written out, and the item says where.
\begin{enumerate}[1.,nosep,leftmargin=*]
\item \emph{Routine measurability.} That event times, hitting times and the attempt times of the lower side are stopping
times for the completed filtration and are attained when finite; that events read from the path up to a stopping time
lie in its $\sigma$-algebra; that the functionals read from the path up to a time are measurable for the history at that
time; and the joint measurability of $(u,\omega)\mapsto X(u)$ used for Tonelli's theorem.
Each follows from one fact, stated after Definition~\ref{A:modelK}: $u\mapsto X(u)$ is right-continuous, piecewise
constant and adapted, with locally finitely many jumps almost surely, and every filtration is completed by the null
sets. Hence $X$ is progressively measurable, which gives the joint measurability, and $X(\tau)$ is
$\mathcal F_\tau$-measurable on $\{\tau<\infty\}$ for every stopping time $\tau$
\citep[see][Ch.~1]{karatzas1991brownian}. The event times $\vartheta_j$ are stopping times (App.~\ref{A:sub-A6}). The
first time $h\ge\tau$ at which $X$ lies in a measurable set $S$ of states is $\tau$ or an event time, so
$\{h\le t\}=(\{\tau\le t\}\cap\{X(\tau)\in S\})\cup\bigcup_j(\{\tau<\vartheta_j\le t\}\cap\{X(\vartheta_j)\in S\})$,
which lies in $\mathcal F_t$, and $h$ is attained when finite. Events read from the path up to a stopping time are
countable unions of events built from the $\vartheta_j$ and the $X(\vartheta_j)$ on $\{\vartheta_j\le\tau\}$, and lie in
$\mathcal F_\tau$. For the lower side these steps are written out in Lemma~\ref{A:LF-Lem9} and after the proof of
Theorem~\ref{A:LF-Thm1}.
\item \emph{The class $\mathfrak X_0$.} Lemmas~\ref{A:ST-N}, \ref{A:T1-PathMeas} and~\ref{A:T1-LemG} are stated and
proved for $X$ and every member of $\mathfrak X_0$, and the reduction of Step~1 of the residual lemma of the exponential
case is Step~3 of the proof of Lemma~\ref{A:LF-Lem6}; nothing of this item is left unwritten.
\end{enumerate}
\end{remark}

\subsection{The new step, I: the hit rule and the miss certificate}\label{A:sec-hitrule}\label{A:sub-A3}

These statements are pathwise, hold in either retention mode, and need no hypothesis on the rates: they hold for any
server obeying Definition~\ref{A:modelK}. They concern a follow-up $r=(i,k+1)$ of any session (fresh, burst or initial)
whose previous turn $(i,k)$ completes at an event of the process ($0\le L_{i,k}<\infty$).
The follow-ups of the initial state (waiting, running, or ending a tool call in progress at time~0) are excluded,
since their previous completion is not an event of the process. Lemma~\ref{A:ST-A1}
is the stack-distance (inclusion) property of LRU of \citet{mattson1970evaluation}, read through the working set of
\citet{denning1968working}, written out for a pool with reservations and FCFS admission.

\paragraph{Notation.}
Fix a follow-up $r=(i,k+1)$, $k\ge1$, sent at $S=S_{i,k+1}$, with previous completion $L=L_{i,k}$, admission
$A=A_{i,k+1}$ and own size $s_i=x_{i,k}$. Let
$\mathcal R$ be the set of requests $q=(j,\cdot)$ with $j\ne i$, $q\prec r$ and $q$ not completed before $L$; let $J$
be the set of sessions $j$ of which $\mathcal R$ contains a request, and for $j\in J$ let $q_j^*$ be the latest request
of $j$ sent before $S$. Define
\[D^+=\sum_{j\in J}e_{q_j^*},\qquad D^-=\sum_{j\in J}x_{q_j^*},\]
\[D^-_{\rm free}=\sum_{j\in J\setminus F}x_{q_j^*},\]
where $F$ is the set of $j\in J$ whose $q_j^*$ is $j$'s final turn and completes before $A$. So $D^\pm$ count the sessions
other than $i$ that sent a request before $S$ which is still outstanding at $L$, each at its latest request sent before
$S$ (a session that sent again in $(L,S)$ counts at its grown size); requests sent after $S$ do not count. $D^-\le D^+$ by
(H2). Both are path quantities: they use sizes of requests that may still run at $A$.

\begin{lemma}\label{A:ST-Fact0}
$q_j^*\in\mathcal R$ for every $j\in J$.
\end{lemma}
\begin{proof}
Let $q\in\mathcal R$ be a request of $j$. If $q_j^*\ne q$, then $q_j^*$ was sent after $q$ completed (a session has one
outstanding request), hence after $L$, so it is not completed before $L$; and $q_j^*\prec r$.
\end{proof}

\begin{lemma}[The hit rule\qstatus{HITRULE}{; }{}\twin{A:ST-A1}]\label{A:ST-A1}
In \modelK{}, in either retention mode, for any server obeying Definition~\ref{A:modelK}, on every path:
\begin{enumerate}[label=(\alph*), ref=\thetheorem(\alph*), leftmargin=*, itemsep=1pt]
\item\label{A:ST-A1a} if $D^++s_i\le\poolM$, then $r$ hits (this uses (H1) and (H2));
\item\label{A:ST-A1b} in keep mode, if $r$ hits then $D^-+s_i\le\poolM$; in free mode, if $r$ hits then
$D^-_{\rm free}+s_i\le\poolM$ (this uses (H2));
\item\label{A:ST-A1c} hence in keep mode with $x_q=e_q$ for every request $q$: $r$ hits if and only if $D+s_i\le\poolM$,
where $D=D^+=D^-$.
\end{enumerate}
\end{lemma}
\begin{proof}
Session $i$'s item is inserted at $L$ and is idle on the event interval $(L,A)$; $r$ hits if and only if it is still
resident just before $A$.

\emph{Step 1: who is admitted before $A$.} By FCFS without skipping, requests are admitted in the order $\prec$. So a
request admitted before $A$ satisfies $q\prec r$, and every $q\prec r$ is admitted before $A$.

\emph{(a)} Suppose $i$'s item is evicted at the admission of some request $q$ at an event $u\in(L,A)$ ($q\ne r$,
because $r$ removes its own item before evicting). By LRU every idle item with recency before $L$ is already gone when
$i$'s item is chosen, and the eviction is needed, so, with $\mathrm{Run}(u)$ the requests running at $u$ and
$\mathrm{Idle}_L(u)$ the idle items inserted after $L$,
\begin{equation}\label{A:ST-A1-1}
\textstyle\sum_{p\in\mathrm{Run}(u)}e_p+e_q+\sum_{\mathrm{Idle}_L(u)}x+s_i>\poolM.
\end{equation}
Each term other than $s_i$ belongs to a request in $\mathcal R$: a request running at $u$ was admitted before $u<A$, so
it is $\prec r$ (Step 1), and it is not completed before $u>L$; $q$ is $\prec r$ and admitted after $L$; an idle item
inserted after $L$ comes from a request completed after $L$ and admitted before $u$, so $\prec r$. Each session $j$
contributes at most one term: it has at most one running request, while it runs $j$ has no idle item (its item was
removed at admission or was not resident), and $q$'s own item was removed before eviction. A running or admitted
request $p$ of $j$ has $e_p\le e_{q_j^*}$ by (H1), because $p\preceq q_j^*$; an idle item of $j$ has $x_p\le e_p\le
e_{q_j^*}$ by (H2). So the left side of~\eqref{A:ST-A1-1} is at most $D^++s_i$, and~\eqref{A:ST-A1-1} gives
$D^++s_i>\poolM$. By contraposition, $D^++s_i\le\poolM$ implies no eviction of $i$'s item in $(L,A)$, so $r$ hits.

\emph{(b)} Suppose $r$ hits. Take $j\in J$. By Lemma~\ref{A:ST-Fact0} and Step 1, $q_j^*$ is admitted before $A$ and not
completed before $L$. Just before $A$, either $q_j^*$ is running and holds $e_{q_j^*}\ge x_{q_j^*}$, or it completed at
some event in $(L,A)$. In the latter case its item (keep mode, or free mode with $j\notin F$) was inserted after $L$, so
it is more recent than $i$'s item. It was not evicted, because LRU would have evicted $i$'s older item first and $i$'s
item is resident. It was not removed by $j$'s next admission, because $j$'s next request is sent after $S$ ($q_j^*$ is
the latest before $S$), hence admitted after $A$ (Step 1). So just before $A$ the pool holds, for every $j\in J$ (resp.
$J\setminus F$), an object of size at least $x_{q_j^*}$, all distinct, and $i$'s item $s_i$. (Inv) gives
$D^-+s_i\le\poolM$ (resp.\ $D^-_{\rm free}+s_i\le\poolM$).

\emph{(c)} With $x=e$, $D^-=D^+$, and (a), (b) give the equivalence.
\end{proof}

\emph{What Lemma~\ref{A:ST-A1} does not say.} It is a statement about \modelK{}: one whole-context item per session, no
shared prefixes, no partial matches, no refresh of idle items, no preemption, and an LRU ordered by the completion order
of the model (App.~\ref{PP:sec} restates it for partial matches under LRU from the tail and for a prefix shared by
all sessions, with FCFS admission and no refresh). With $x<e$ there is no ``if and only if'' with either $D^+$ or $D^-$, and in free mode there is none with
$D^+$ even when $x=e$. (H1) is needed for (a): with reservations that shrink within a session, (a) fails.

\paragraph{The miss certificate at the send.}
Let $\mathrm{Out}(t)$ be the set of requests of sessions other than $i$ outstanding at $t$ (sent before $t$, completed
after $t$), and $\mathrm{Out}_{\rm nf}(t)$ its non-final ones. For each request $q$ let $\underline x_q\le x_q$ be a
lower bound known at $q$'s send, for example $\underline x_q=x_{\min}$. $S^-$ is the event state just before the send
of $r$.

\begin{lemma}[A miss certificate\qstatus{HITRULE}{; }{}\twin{A:ST-A2b}]\label{A:ST-A2b}
Under the hypotheses of Lemma~\ref{A:ST-A1}: in keep mode, if $\sum_{q\in\mathrm{Out}(S^-)}\underline x_q+s_i>\poolM$,
then $r$ misses; in free mode, the same with $\mathrm{Out}_{\rm nf}(S^-)$.
\end{lemma}
\begin{proof}
A request $q$ of $j$ outstanding at $S^-$ is $\prec r$ and not completed before $L\le S$; it is $j$'s latest request
sent before $S$, so $q=q_j^*$ and $j\in J$. In free mode $q$ is non-final, so $j\notin F$. Hence
$\sum_{\mathrm{Out}(S^-)}\underline x_q\le\sum_{\mathrm{Out}(S^-)}x_q\le D^-$ (resp.\ $\le D^-_{\rm free}$); apply
Lemma~\ref{A:ST-A1b}.
\end{proof}

Fig.~\ref{fig:certificate} draws this certificate in keep mode.
\input{floats/fig_certificate}

\subsection{The new step, II: the forced-miss coupling and the trap}\label{A:sub-trap}\label{A:sub-A8}
This sub-section proves the trap above the threshold, Proposition~\ref{A:UI-St2}, in full: the forced-miss process
$X^F$ (Definition~\ref{A:UI-DefXF}); its agreement with $X$ up to $t_0$ and on the event that the outstanding
requests fill the pool at every later send (Lemmas~\ref{A:UI-LemA} and~\ref{A:UI-LemCpp}), which rests on the miss
certificate of App.~\ref{A:sec-hitrule}; the exit bound (Lemma~\ref{A:UI-LemEfminf}); and the reachability argument
of the proof of the proposition. The linear bound and the conditional bound that follow from these are stated in
App.~\ref{A:sec-steps}.

\paragraph{Hypotheses and units.}
Unless a statement lists its own hypotheses, App.~\ref{A:sub-A8}, Corollary~\ref{A:UI-St3} and Proposition~\ref{A:UI-St4} assume (K$_{\rm fm}$), keep mode, (C), (R), (Hi) and
(U$_\infty$) with its constants $b'\ge1$ and $\muinf\in(0,\muhi]$, and $\lambda>\muinf\lmiss$, that is $\rhoK>\muinf$;
each bound holds at every instant of every path, in the state that governs that instant (App.~\ref{A:sub-A1}). The
exponential forms assume (K) in place of (K$_{\rm fm}$). Neither (I), nor (Sat$^m$-1), nor any lower bound on the rate
is assumed. Statements are in theorem units unless they say ``normalized units''. The proofs of App.~\ref{A:sub-A8} are in units normalized by $\muhi$ (Lemma~\ref{A:UI-Lem0p}): there $\muhi=1$, the bound of
(U$_\infty$) is $\beta=\muinf/\muhi\in(0,1]$, the quantities $\rhoK$, $\rhoK'$, $c_{\min}$, $c^m_k$, $\Wmax$, $V$ and
$A^m$ are those of the normalized costs, and $\rhoK>\beta$; $R_{\max}$, $\poolM/x_{\min}$, $b'$, $\lambda$, $P_Z$, $K$,
counts and times do not change. We write $b_C=R_{\max}+1/c_{\min}$, the bound of Lemma~\ref{A:UI-LemC} on the
completions in a window of length 1 (in theorem units $R_{\max}+\muhi/c_{\min}$). By (Hi), the process built with the
truncated rule $\sigma'$ of App.~\ref{A:sub-A2} is $X$, so $X$ lies in the class $\mathfrak X$ of
App.~\ref{A:sub-A2}, hence in $\mathfrak X_0$, and the lemmas of App.~\ref{A:sub-A4} apply to $X$.

\paragraph{Notation.}
$X(u)$ is the state after all events at times $\le u$; the state after the $n$-th event is \emph{current} at every
$t\in[t_n,t_{n+1}]$. $n$, $n_{\rm tool}$ and $\outreq=n-n_{\rm tool}$ count the present sessions, those in a tool call,
and those with a request outstanding. For a tool call $c=(j,k)\in\mathcal C$, $L_c$ is its start and
$\Gamma_c=L_c+Z_c$ its end; $\mathcal C_0$ is the finite set of tool calls in progress at time 0, for which $L_c=0$; on
$\{L_c>t\}$ the residual of $c$ at $t$ is $Z_c$. $\sigma_0$ is the end of the last tool call of $\mathcal C_0$
($\sigma_0=0$ if there is none). $N(t)=N_{\rm arr}(0,t]$ counts the Poisson arrivals, and the $l$-th Poisson arrival
after $t$ has the fresh label $N(t)+l$. $\Pi_t$ is the sequence of Poisson epochs after $t$, shifted by $-t$, marked by
the turn counts of their sessions; $\Pi$ is a Poisson($\lambda$) process with i.i.d.\ marks of the law of $T$,
$N_\Pi(s)$ its number of epochs in $(0,s]$, and $A(s)=\sum_{l\le N_\Pi(s)}\sum_{k\le T_l}c^m_k$. $\mathcal T_{t_0}$
is the event that no follow-up sent at a time $>t_0$ is admitted with a hit (a follow-up that is never admitted is not a
hit), $\mathcal T=\bigcup_{m\in\mathbb N}\mathcal T_m$, $\mathcal B_{t_0}=\mathcal T_{t_0}\cap\{\outreq(t)\ge b'\text{
for every }t\ge t_0\}$ and $\mathcal B=\bigcup_{m\in\mathbb N}\mathcal B_m$. For a deterministic $t_0$, $V(t_0)$ is
the sum over the sessions present in $X(t_0)$ of: the work still owed at $t_0$ to a running request; $c^h_k$ for a
waiting request $(j,k)$; $c^m_k$ for every turn not yet sent. $\bar G_\ge(y)=P(Z\ge y)$ and $\bar G_>(y)=P(Z>y)$. For
a follow-up $r=(i,k+1)$ sent at $S$, $S^-$ is the event state just before its send, $\mathrm{Out}(S^-)$ the set of
requests of sessions other than $i$ outstanding in it, and $s_i=x_{i,k}$ the size of the item that turn $k$ of session $i$ leaves.

\begin{proposition}[The trap above the threshold\qstatus{UINFFM}{; }{}\twin{A:UI-St2}]\label{A:UI-St2}\label{A:UI-St1}
Assume (K$_{\rm fm}$), keep mode, (C), (R), (Hi), (U$_\infty$) and $\lambda>\muinf\lmiss$. Then for every pool
$\poolM\ge\Emax$ and every choice of hit costs, almost surely there is a finite random time $t^*$ such that no follow-up
sent after $t^*$ is admitted with a hit: $P(\mathcal T)=1$. Moreover, almost surely $\outreq(t)\ge b'$ for every large
$t$. Neither (I) nor any lower bound on the rate is used.
\end{proposition}

\begin{definition}[The forced-miss process\twin{A:UI-DefXF}]\label{A:UI-DefXF}
Fix a deterministic $t_0\ge0$. $X^F=X^F_{t_0}$ is built from the same driving data and the same $U$ as $X$, with the
rate rule $\sigma''$ of Lemma~\ref{A:UI-LemT}, the truncated admission rule of App.~\ref{A:sub-A2}, and the
miss-declaration rule
$\phi_{t_0}$ that declares every follow-up sent at a time $>t_0$ a miss at its admission: its own item, if resident, is
discarded, and it gets the work $c^m_k$. The declaration is applied to the candidate admission before the legality test
of App.~\ref{A:sub-A2}. A superscript $F$ marks the quantities of $X^F$; $E^\circ_{t_0}$ and the filtration
$(\mathcal F^F_t)$ are defined with this $X^F$.
\end{definition}

Lemma~\ref{A:UI-LemT}\,(iv) and Lemma~\ref{A:UI-LemC} apply to $X^F$. Its path is a measurable function of the driving
data and $U$: it is a countable composition of measurable maps (App.~\ref{A:sub-A2}), and $\sigma''$ is measurable by
Lemma~\ref{A:UI-LemT}\,(i). It is locally finite on the probability-one event on which finitely many sessions arrive in
every bounded interval: each session has at most $K$ requests, each request has one send, one admission and one
completion, and each eviction removes an item that was in the initial state or was inserted at a completion. No rate
enters this count.

\begin{lemma}[Agreement up to $t_0$\twin{A:UI-LemA}]\label{A:UI-LemA}
On locally finite paths, $X$ and $X^F$ have the same events, with the same revealed data, at all times $\le t_0$, and
the first event of $X^F$ after these is at a time $>t_0$ (if there is one). Hence $X^F(t_0)=X(t_0)$, the paths up to
$t_0$ agree, $\mathcal F^F_{t_0}=\mathcal F_{t_0}$, and for every $c\in\mathcal C$, $\{L^F_c>t_0\}=\{L_c>t_0\}$ and
$L^F_c=L_c$ on $\{L_c\le t_0\}$.
\end{lemma}

\begin{proof}
By Lemma~\ref{A:UI-LemT}\,(iii), $X$ is the process built with $\sigma''$, the truncated admission rule and the
miss-declaration rule that declares nothing. Let $n_0<\infty$ be the number of events of $X$ at times $\le t_0$. Let
$n\le n_0$ and suppose the first $n$ events agree, with the same data; so both processes have the history $\mathcal
E_n$ of $X$, and $t_n\le t_0$. The next arrival and the ends of the tool calls in progress are the same. The rates are
the same function $\sigma''$ of the same history and the remaining works agree, so the candidate completions agree. The
candidate admission is the same function of $(\mathcal E_n,U)$. If the request it names is waiting in the state after
event $n$, that request was sent at an event of index $\le n$, hence at a time $\le t_n\le t_0$, and $\phi_{t_0}$
declares nothing for it; if it is not waiting, the candidate fails condition (a) of the legality test in both
processes. Either way the legality test, which reads the same state with the same decision, gives the same answer in
both. So the candidate objects agree, with their times, and the $(n+1)$-th events agree, with the same data. For $n<n_0$
this is the event $n+1$ of $X$, at a time $\le t_0$. For $n=n_0$ it shows that the $(n_0+1)$-th event of $X^F$, if
any, is that of $X$, which is at a time $>t_0$. The filtrations at $t_0$ are generated by the same arrival data, the
same $U$ and the same path up to $t_0$, so they are equal. A start $L_c\le t_0$ (the completion of turn $k$ at a time
$\le t_0$, or time 0 for a tool call of $\mathcal C_0$) is an event of both paths up to $t_0$, at the same time. If
$L_c>t_0$, no event of $X$ at a time $\le t_0$ is that start, and the events of $X^F$ at times $\le t_0$ are those of
$X$, so $L^F_c>t_0$.
\end{proof}

\begin{lemma}[Coupling on an open window\twin{A:UI-LemCpp}]\label{A:UI-LemCpp}
Let $E^\circ_{t_0}$ be the event: every follow-up $r=(i,k+1)$ of $X^F$ sent at a time $S>t_0$ has its previous
completion at an event of the process, and at the event state $S^-$ of $X^F$ just before its send,
$x_{\min}|\mathrm{Out}^F(S^-)|+s_i>\poolM$. In keep mode, on $E^\circ_{t_0}$ and on locally finite paths, $X=X^F$ event
by event; in particular no follow-up of $X$ sent after $t_0$ is admitted with a hit.
\end{lemma}

\begin{proof}
Both processes are built with $\sigma''$ and the truncated admission rule ($X$ by Lemma~\ref{A:UI-LemT}\,(iii)). We
argue by induction over the event sequence, which is well ordered on locally finite paths. Suppose $X$ and $X^F$ agree on
the first $m$ events, with the same data, hence with the same pool after them. The next arrival, the ends of the tool
calls in progress and the candidate completions (the same rule at the same history, the same remaining works) agree, and
so does the candidate admission (the same function of the history and $U$), except possibly its hit decision when it
admits a follow-up $r$ sent after $t_0$. If the candidate admission is legal for $X$, it is legal for $X^F$:
conditions (a), (b) read the same state; the forced-miss declaration is applied before the test; and the own item of a
follow-up sent after $t_0$, if resident, leaves the idle set in both (removed at a hit in $X$, discarded in $X^F$), so
LRU prescribes the same evictions. If it is illegal for $X$, it is not the $(m+1)$-th event of $X$ (every event of $X$
obeys the rules of Definition~\ref{A:modelK}), so an object common to both processes precedes it in the event order, as
in the proof of Lemma~\ref{A:UI-LemT}\,(iii). In both cases the $(m+1)$-th event is the same object in both, at the
same time. If it is the admission of a follow-up $r=(i,k+1)$ sent at $S>t_0$, then $S$ and the state $S^-$ are
among the agreed events, so $\mathrm{Out}(S^-)=\mathrm{Out}^F(S^-)$ and $s_i$ is the same. On $E^\circ_{t_0}$, $r$ is
in the scope of the certificates of App.~\ref{A:sub-A3} (its previous completion is an event of the process) and
$x_{\min}|\mathrm{Out}(S^-)|+s_i>\poolM$ in $X$. The miss certificate at the send, Lemma~\ref{A:ST-A2b} (any server of
the construction, keep mode, with the lower bound $x_{\min}$ on the item size of every outstanding request, known at
every send), applied to $X$, gives that $r$ misses in $X$: $i$'s item is not resident at the admission in $X$, hence not
in $X^F$ (same pool). The discard of $X^F$ is void, both evict by the same rule, and both give $r$ the work
$c^m_{k+1}$. So the $(m+1)$-th events agree, with the same data. Hence $X=X^F$. In $X^F$ every follow-up sent after
$t_0$ that is admitted is declared a miss, so in $X$ every such follow-up misses.
\end{proof}

\begin{lemma}[Two elementary bounds\twin{A:FM-Eq01}]\label{A:FM-Eq01}
For $\eta>0$ and $a\ge0$,
\[
\sum_{p\ge1}\bar G_\ge(\eta p+a)\le\frac{E[(Z-a)^+]}\eta,\qquad\sum_{i\ge0}\bar G_>(i)\le1+EZ.\hspace{-1em}
\]
Moreover $E[(Z-a)^+]\to0$ as $a\to\infty$.
\end{lemma}

\begin{proof}
For $y\in[\eta(p-1),\eta p)$, $\bar G_\ge(\eta p+a)\le\bar G_\ge(y+a)$, so $\eta\,\bar G_\ge(\eta p+a)\le
\int_{\eta(p-1)}^{\eta p}\bar G_\ge(y+a)\,dy$; summing, the left side is at most $\eta^{-1}\int_0^\infty P(Z-a\ge
y)\,dy=\eta^{-1}E[(Z-a)^+]$. Likewise $\bar G_>(i)\le\int_{i-1}^i\bar G_>(y)\,dy$ for $i\ge1$, and
$\int_0^\infty\bar G_>=EZ$. The last claim is dominated convergence: $(Z-a)^+\le Z$ and $EZ<\infty$.
\end{proof}

\begin{lemma}[The exit bound under the upper bound (U$_\infty$)\twin{A:UI-LemEfminf}]\label{A:UI-LemEfminf}
Normalized units. Assume (K$_{\rm fm}$), keep mode, (C), (R), (Hi) and (U$_\infty$) (total rate at most 1 always and at
most $\beta$ at every $t$ with $\outreq(X(t))\ge b'$), and $\rhoK>\beta$. Fix $\rhoK'\in(\beta,\rhoK)$ and put
\[
\eta=\min\Big\{\frac{c_{\min}^2}{2\Wmax},\ \frac{(\rhoK'-\beta)\,c_{\min}}{2\lambda\Wmax}\Big\},
\]
\[
\Lambda_\eta(t_0)=\frac{V(t_0)}{\Wmax}-n_{\rm tool}(t_0)-\frac{\eta}{c_{\min}}\,n(t_0)
\]
for a deterministic $t_0>t_B$, read in $X(t_0)$. For $\delta\in(0,1)$ let $C_G\ge0$ (work) and $C_H\ge0$ (count)
satisfy $P(G^c)+P(H^c)\le2\delta/3$, where
\begin{align*}
G&=\{A(s)\ge\rhoK's-C_G\ \ \forall s\ge0\},\\
H&=\{N_\Pi(s)\le2\lambda s+C_H\ \ \forall s\ge0\};
\end{align*}
let $a=a_\delta\ge0$ satisfy $(K/\eta)E[(Z-a)^+]\le\delta/3$, and put
\[
v_\delta=\max\Big(\frac{\poolM}{x_{\min}},b'\Big)+\frac{C_G}{\Wmax}+R_{\max}+\frac{\eta C_H+a}{c_{\min}}.
\]
Let $D_{t_0}=\{\Lambda_\eta(t_0)\ge v_\delta\}\cap\{\sigma_0<t_0\}$. Then almost surely on $D_{t_0}$
\[
P(E^\circ_{t_0}\mid\mathcal F_{t_0})\ge1-\delta,\qquad P(\mathcal B_{t_0}\mid\mathcal F_{t_0})\ge1-\delta,
\]
\[
P(\mathcal T_{t_0}\mid\mathcal F_{t_0})\ge1-\delta.
\]
\end{lemma}

\begin{proof}
\emph{Step 1 (measurability).} $\Lambda_\eta(t_0)$ is read from the path up to $t_0$, $U$ and the turn counts of the
present sessions, so it is $\mathcal F_{t_0}$-measurable; so is $\{\sigma_0<t_0\}$ (whether the finitely many tool
calls of $\mathcal C_0$ ended before $t_0$ is read from the path). So $D_{t_0}\in\mathcal F_{t_0}$. $\mathcal T_{t_0}$
is an event of the path. On locally finite paths $u\mapsto X(u)$ is right-continuous and piecewise constant, so
``$\outreq(t)\ge b'$ for every $t\ge t_0$'' may be checked at $t_0$ and at the rational $t>t_0$ (if
$\outreq(X(t))<b'$, then $X(u)=X(t)$ for $u$ in some $[t,t+h)$, which contains a rational); with the completed
filtration, $\mathcal B_{t_0}$ is an event. $E^\circ_{t_0}$ is an event of the path of $X^F$, a measurable function of
the driving data and $U$.

\emph{Step 2 (work).} For $t\ge t_0$ value each session present in an event state of $X^F$ current at $t$ at: the work
still owed at time $t$ to its running request; $c^h_k$ for a waiting request $(j,k)$ sent at a time $\le t_0$; $c^m_k$
for a waiting request sent at a time $>t_0$; $c^m_k$ for every turn not yet sent. Call the total $V^F$. In
$X^F(t_0)=X(t_0)$ (Lemma~\ref{A:UI-LemA}) at time $t_0$ it is $V(t_0)$, since every request waiting there was sent at a
time $\le t_0$.

\emph{Jumps.} An event after the events at times $\le t_0$ is at a time $>t_0$. At an arrival, $V^F$ jumps up by the
session's $\sum_{k\le T}c^m_k$: all its turns are sent after $t_0$; turn 1 misses ($c^h_1=c^m_1$) and every later turn
is declared a miss. At the admission of a waiting request sent at a time $\le t_0$ the value changes from $c^h_k$ to the
request's work, $c^h_k$ or $c^m_k$: by $\ge0$. A send moves a turn from ``not sent'' ($c^m_k$) to ``waiting, sent after
$t_0$'' ($c^m_k$). The admission of a request sent after $t_0$ moves $c^m_k$ to the owed work $c^m_k$ (turn 1 misses; a
follow-up is declared a miss). A completion removes an owed amount 0, and a session that leaves has no turn not yet
sent. An eviction changes nothing. So no event lowers $V^F$. \emph{Between events} the owed works decrease at the rates
of the running requests, so $V^F$ decreases at the total rate $\sigma^F(u)$ of $X^F$; on $[t^F_m,t^F_{m+1})$ this is
the total of $\sigma''$ at $\mathcal E^F_m$.

(W1) For every $t>t_0$ and every event state of $X^F$ current at $t$,
\begin{equation}\label{A:UI-W1}
V^F\ \ge\ V(t_0)+A^m(t_0,t)-\int_{t_0}^t\sigma^F(u)\,du,
\end{equation}
with $A^m(t_0,t)$ the miss-valued work $\sum_{k\le T}c^m_k$ of the Poisson arrivals in the open interval $(t_0,t)$ (no
burst after $t_0>t_B$). \emph{Proof.} Let the event state be the state after event $n$ of $X^F$,
$t^F_n\le t\le t^F_{n+1}$, and let $n_0$ be the index of the last event at a time $\le t_0$ (the same in both processes,
Lemma~\ref{A:UI-LemA}). Then $n\ge n_0$: if $n<n_0$, then $t^F_{n+1}\le t^F_{n_0}\le t_0<t$, against $t\le
t^F_{n+1}$. From event state $n_0$ at time $t_0$ to event state $n$ at time $t$, $V^F$ changes by the jumps of the
events $n_0+1,\dots,n$, all $\ge0$, minus the service delivered on $[t_0,t)$, which is $\int_{t_0}^t\sigma^F$. Every
arrival at a time in $(t_0,t)$ is among the events $n_0+1,\dots,n$: if $t^F_n<t$, no event lies in $(t^F_n,t)$ and
every event at time $t^F_n$ has index $\le n$, since $t^F_{n+1}\ge t>t^F_n$; if $t^F_n=t$, every event at a time $<t$
has index $<n$; and the arrival comes after the events at times $\le t_0$. So the jumps add at least $A^m(t_0,t)$.

(W3) If $\outreq(X^F(u))\ge b'$ for every $u\in[t_0,t)$, then $\int_{t_0}^t\sigma^F(u)\,du\le\beta(t-t_0)$.
\emph{Proof.} For $u\in[t_0,t)$ let $m$ be the index with $t^F_m\le u<t^F_{m+1}$. The rate at $u$ is the total of
$\sigma''$ at $\mathcal E^F_m$, and the state after event $m$ is $X^F(u)$. It has at least $b'$ outstanding requests, so
$\gamma(\mathcal E^F_m)=\beta$ and the rate at $u$ is at most $\beta$ (Lemma~\ref{A:UI-LemT}\,(i)).

(W4) Each session present in an event state of $X^F$ is worth at most $\Wmax$ in $V^F$: its current turn at most
$c^m_k$ (owed work at most the work $w_q\le c^m_k$; for a request already running at time 0, by item 10 of \modelK{}),
and each later turn $c^m_k$. So $n^F\ge V^F/\Wmax$. In particular $n(t_0)\ge V(t_0)/\Wmax$ and
$\outreq(t_0)=n(t_0)-n_{\rm tool}(t_0)\ge\Lambda_\eta(t_0)$, since $\eta\,n(t_0)/c_{\min}\ge0$.

\emph{Step 3 (three events).} By Lemma~\ref{A:LF-Lem6}\,(a) with $n=0$, applied to $X$ at the deterministic time
$t_0$, the process $\Pi_{t_0}$ is independent of $\mathcal F_{t_0}$ and has the law of $\Pi$. Let
$G_{t_0}=\{A^m(t_0,t_0+s]\ge\rhoK's-C_G\ \forall s\ge0\}$ and $H_{t_0}=\{N_{\rm arr}(t_0,t_0+s]\le2\lambda s+C_H\
\forall s\ge0\}$, the events $G$, $H$ for $\Pi_{t_0}$ (no burst after $t_0>t_B$). So $P(G_{t_0}^c\mid\mathcal
F_{t_0})=P(G^c)$ and $P(H_{t_0}^c\mid\mathcal F_{t_0})=P(H^c)$, constants that do not depend on $t_0$. Such $C_G$,
$C_H$ exist: by the strong law, $A(s)/s\to\lambda E[\sum_{k\le T}c^m_k]=\rhoK>\rhoK'$ and $N_\Pi(s)/s\to\lambda<2\lambda$
almost surely; $A$ and $N_\Pi$ are non-decreasing in $s$, so $\inf_{s\ge0}(A(s)-\rhoK's)$ and
$\sup_{s\ge0}(N_\Pi(s)-2\lambda s)$ are finite almost surely, and $P(G^c)$, $P(H^c)$ tend to 0 as $C_G,C_H\to\infty$.
Remark~\ref{A:UI-RemL} gives explicit values. $\sigma_0<\infty$ almost surely, since the initial residuals are finitely
many and almost surely finite.

\emph{Step 4 (positions; the event $\Omega_a$).} The sessions present in $X(t_0)$ get the positions $1,\dots,n(t_0)$ in
a fixed order of labels (the initial sessions, then the burst sessions, then the fresh ones by label); the $l$-th Poisson arrival after $t_0$ gets the position $n(t_0)+l$ and has the fresh label $N(t_0)+l$.
The label $\mu(p)$ at position $p$ is $\mathcal F_{t_0}$-measurable, and $p\mapsto\mu(p)$ is injective. Put
$c_p=\eta p+a$ and
\begin{multline*}
\Omega_a=\big\{Z_{\mu(p),k}<c_p\ \text{for every }p\ge1\text{ and }k\le K\\
\text{with }L^F_{\mu(p),k}>t_0\big\}.
\end{multline*}
Lemma~\ref{A:UI-LemA} gives $\{L^F_{\mu(p),k}>t_0\}=\{L_{\mu(p),k}>t_0\}$ (decompose over the countably many values of
$\mu(p)$; both sides lie in $\mathcal F_{t_0}$), so the event can be read in $X$. On $\{L_c>t_0\}$ the tool call $c$
has not started, so $c\notin\mathcal C_0$, it has not ended, and its residual at $t_0$ is $Z_c$. Lemma~\ref{A:LF-Lem6}\,(b),
applied to $X$ at $t_0$ with the one-entry list $(\mu(p),k)$, the event $A'\cap\{L_{\mu(p),k}>t_0\}$ for
$A'\in\mathcal F_{t_0}$, and $g=\mathbf 1_{[c_p,\infty)}$, gives
\begin{align*}
&P\big(Z_{\mu(p),k}\ge c_p,\ L^F_{\mu(p),k}>t_0\mid\mathcal F_{t_0}\big)\\
&\qquad=\bar G_\ge(c_p)\,\mathbf 1\{L_{\mu(p),k}>t_0\}\le\bar G_\ge(\eta p+a).
\end{align*}
A union bound over $p\ge1$ and $k\le K$ and Lemma~\ref{A:FM-Eq01} give
\[
P(\Omega_a^c\mid\mathcal F_{t_0})\le K\sum_{p\ge1}\bar G_\ge(\eta p+a)\le\frac K\eta E[(Z-a)^+]\le\frac\delta3.
\]
$a_\delta$ exists because $E[(Z-a)^+]\to0$ as $a\to\infty$ (Lemma~\ref{A:FM-Eq01}). So no residual lemma is needed for
$X^F$.

\emph{Step 5 (sessions in tool calls; the global bound).} On $H_{t_0}\cap\Omega_a$, for every $t>t_0$, with
$s=t-t_0$, at every event state of $X^F$ current at $t$,
\begin{equation}\label{A:UI-S5}
n^F_{\rm tool}\le n_{\rm tool}(t_0)+R_{\max}+\frac{\eta\,n(t_0)+\eta(2\lambda s+C_H)+a}{c_{\min}}.
\end{equation}
\emph{Proof.} Let $N_t=n(t_0)+N_{\rm arr}(t_0,t]$ and $h=\eta N_t+a$. The event state is $X(t_0)$ (when no event of
$X^F$ lies in $(t_0,t)$ and it is the state after the last event at a time $\le t_0$), or the state after an event at a
time in $(t_0,t]$. A session in a tool call in it is either in the tool call it was in at $t_0$ (at most
$n_{\rm tool}(t_0)$ sessions), or in a tool call $(\mu(p),k)$ that started at a completion
$\tau=L^F_{\mu(p),k}\in(t_0,t]$ of $X^F$, with $p\le N_t$ (only sessions present at $t_0$ or arriving in $(t_0,t]$
complete anything in $(t_0,t]$; no burst after $t_0>t_B$). That tool call has not ended in the state, so
$\tau+Z_{\mu(p),k}\ge t$: an end at a time $<t$ would be an event of index at most that of the state, by the index
argument of (W1). If $\tau\le t-h$, then $Z_{\mu(p),k}\ge h=\eta N_t+a\ge\eta p+a=c_p$ (as $p\le N_t$) with
$L^F_{\mu(p),k}>t_0$, which $\Omega_a$ excludes. So $\tau\in(\max(t_0,t-h),t]$, a window of length at most $h$ that
starts at a time $\ge0$. By Lemma~\ref{A:UI-LemC} for $X^F$ (valid by Lemma~\ref{A:UI-LemT}\,(iv)) at most
$R_{\max}+h/c_{\min}$ completions lie there, and each starts at most one tool call. On $H_{t_0}$,
$N_t\le n(t_0)+2\lambda s+C_H$, so $h\le\eta n(t_0)+\eta(2\lambda s+C_H)+a$.

\emph{Step 6 (work; the bound (U$_\infty$)).} On $G_{t_0}$: for every $t>t_0$ such that $\outreq(X^F(u))\ge b'$ for
every $u\in[t_0,t)$, and for every event state of $X^F$ current at $t$, with $s=t-t_0$,
\begin{equation}\label{A:UI-S6}
n^F\ \ge\ \frac{V(t_0)-C_G+(\rhoK'-\beta)s}{\Wmax}.
\end{equation}
\emph{Proof.} (W1), (W3) and (W4) give $n^F\ge(V(t_0)+A^m(t_0,t)-\beta s)/\Wmax$. On $G_{t_0}$,
$A^m(t_0,t)\ge\rhoK's-C_G$: $A^m(t_0,t)=\lim_{s'\uparrow s}A^m(t_0,t_0+s']$, since $(t_0,t)$ is the increasing union of
the $(t_0,t_0+s']$, $s'<s$, and $A^m(t_0,t_0+s']\ge\rhoK's'-C_G$ for every $s'$.

\emph{Step 7 (the combined bound).} On $G_{t_0}\cap H_{t_0}\cap\Omega_a$, at every event state of $X^F$ current at a
$t$ as in Step 6, by \eqref{A:UI-S5} and \eqref{A:UI-S6},
\begin{align*}
\outreq^F&=n^F-n^F_{\rm tool}\\
&\ge\Lambda_\eta(t_0)-\frac{C_G}{\Wmax}-R_{\max}-\frac{\eta C_H+a}{c_{\min}}\\
&\quad+s\Big(\frac{\rhoK'-\beta}{\Wmax}-\frac{2\eta\lambda}{c_{\min}}\Big)\\
&\ge\Lambda_\eta(t_0)-\frac{C_G}{\Wmax}-R_{\max}-\frac{\eta C_H+a}{c_{\min}},
\end{align*}
because $\eta\le(\rhoK'-\beta)c_{\min}/(2\lambda\Wmax)$ makes the coefficient of $s$ non-negative. On $D_{t_0}$ the
right side is at least $\max(\poolM/x_{\min},b')$.

\emph{Step 8 (the outstanding requests of $X^F$ never fall below $b'$).} Work on $D_{t_0}\cap G_{t_0}\cap H_{t_0}\cap\Omega_a$ and
on locally finite paths. Let
\[
\tau_\downarrow=\inf\{u\ge t_0:\ \outreq(X^F(u))<b'\}\qquad(\inf\emptyset=\infty),
\]
the first time at which the state after all events at times $\le u$ has fewer than $b'$ outstanding requests.
(a) $\outreq(X^F(t_0))=\outreq(t_0)\ge\Lambda_\eta(t_0)\ge v_\delta\ge b'$ (Lemma~\ref{A:UI-LemA}, (W4)). The last
inequality holds because $C_G/\Wmax$, $R_{\max}$ and $(\eta C_H+a)/c_{\min}$ are $\ge0$ ($\eta>0$, $C_H\ge0$, $a\ge0$).
So $t_0$ is not in the set.
(b) If $\tau_\downarrow<\infty$ the infimum is attained: take $u_j$ in the set with $u_j\downarrow\tau_\downarrow$; by
right-continuity and piecewise constancy, $X^F(u_j)=X^F(\tau_\downarrow)$ for $j$ large. So
$\outreq(X^F(\tau_\downarrow))<b'$, and by (a), $\tau_\downarrow>t_0$.
(c) Let $t\in(t_0,\tau_\downarrow]$, $t<\infty$. Every $u\in[t_0,t)$ has $u<\tau_\downarrow$, hence
$\outreq(X^F(u))\ge b'$. So Step 7 applies at $t$: every event state of $X^F$ current at $t$ has
$\outreq^F\ge\max(\poolM/x_{\min},b')$.
(d) If $\tau_\downarrow<\infty$, then $X^F(\tau_\downarrow)$ is an event state current at $\tau_\downarrow$ (the state
after the last event at a time $\le\tau_\downarrow$; the next event is at a time $>\tau_\downarrow$), and
$\tau_\downarrow\in(t_0,\tau_\downarrow]$. By (c) it has $\outreq^F\ge b'$, against (b). So $\tau_\downarrow=\infty$.
(e) Hence the hypothesis of Step 6 holds for every $t>t_0$, and every event state of $X^F$ current at a time $t>t_0$
has $\outreq^F\ge\max(\poolM/x_{\min},b')$.

\emph{Why the states $X^F(u)$, and what is current at $\tau_\downarrow$.} The rate on a non-empty interval
$[t^F_m,t^F_{m+1})$ is fixed by the state after event $m$, which is $X^F(u)$ for $u$ in that interval; an event state
followed at the same instant by another event governs an empty interval and fixes no rate. So the bound on
$\int_{t_0}^t\sigma^F$ in (W3) needs $\outreq\ge b'$ only in the states $X^F(u)$, $u\in[t_0,t)$, and $\tau_\downarrow$
is defined with them. If $\tau_\downarrow<\infty$, at least one event occurs at the instant $\tau_\downarrow$ (the
state changes there), and the event states current at $\tau_\downarrow$ are: the state after the last event at a time
$<\tau_\downarrow$, the states after each of the events at $\tau_\downarrow$, and the last of these,
$X^F(\tau_\downarrow)$. The bound of (c) holds at all of them, because each needs the rate bound only on
$[t_0,\tau_\downarrow)$; the contradiction uses $X^F(\tau_\downarrow)$. $\tau_\downarrow$ is a stopping time of
$(\mathcal F^F_t)$ (a hitting time of a set of states by a right-continuous, piecewise-constant adapted process, with the
completed filtration), but the argument is pathwise and does not use this.

\emph{Step 9 (conclusion).} On $D_{t_0}\cap G_{t_0}\cap H_{t_0}\cap\Omega_a$, on locally finite paths, let
$r=(i,k+1)$ be a follow-up of $X^F$ sent at $S>t_0$. Its previous completion is an event of the process: the only
follow-ups without one end a tool call of $\mathcal C_0$, and those are sent at times $\le\sigma_0<t_0$ (the tool calls
of $\mathcal C_0$ end at the same times in $X$ and $X^F$, the driving variables $Z_c$). The state $S^-$ is current at
$S>t_0$, so by Step 8(e) $x_{\min}\outreq^F(S^-)\ge\poolM$. The sender is in a tool call at $S^-$, so every outstanding
request in $S^-$ belongs to another session and $|\mathrm{Out}^F(S^-)|=\outreq^F(S^-)$; and $s_i=x_{i,k}\ge x_{\min}>0$
(H2). So $x_{\min}|\mathrm{Out}^F(S^-)|+s_i>\poolM$: $E^\circ_{t_0}$ holds. Since $D_{t_0}\in\mathcal F_{t_0}$, almost
surely on $D_{t_0}$,
\begin{align*}
P(E^\circ_{t_0}\mid\mathcal F_{t_0})&\ge1-P(G^c)-P(H^c)-P(\Omega_a^c\mid\mathcal F_{t_0})\\
&\ge1-\delta.
\end{align*}
By Lemma~\ref{A:UI-LemCpp}, on $E^\circ_{t_0}$ (and locally finite paths) $X=X^F$ event by event and $X$ is trapped
from $t_0$. On $D_{t_0}\cap G_{t_0}\cap H_{t_0}\cap\Omega_a$, moreover, $\outreq(t)\ge b'$ for every $t\ge t_0$: at
$t_0$ by Step 8(a), and for $t>t_0$ because $X(t)=X^F(t)$ is an event state current at $t$ (Step 8(e)). So, up to the
null set of paths that are not locally finite, this event lies in $\mathcal B_{t_0}\subseteq\mathcal T_{t_0}$, and the
other two inequalities follow.
\end{proof}

\begin{remark}[The exponential form\twin{A:UI-RemEinf}]\label{A:UI-RemEinf}
Under (K) in place of (K$_{\rm fm}$), Lemma~\ref{A:UI-LemEfminf} holds with
\[
\Lambda(t_0)=\frac{V(t_0)}{\Wmax}-n_{\rm tool}(t_0)-\frac{2\bar z}{c_{\min}}\log\big(1+n(t_0)\big)
\]
in place of $\Lambda_\eta(t_0)$, $a=\log(3K/\delta)$,
\[
\Gamma_*=\sup_{s\ge0}\Big[\frac{2\bar z}{c_{\min}}\log(1+C_H+2\lambda s)-\frac{(\rhoK'-\beta)s}{\Wmax}\Big],
\]
\[
v_\delta=\max\Big(\frac{\poolM}{x_{\min}},b'\Big)+\frac{C_G}{\Wmax}+R_{\max}+\frac{\bar za}{c_{\min}}+\Gamma_*,
\]
and $D_{t_0}=\{\Lambda(t_0)\ge v_\delta\}\cap\{\sigma_0<t_0\}$. The proof is that of Lemma~\ref{A:UI-LemEfminf} with
Steps 4, 5 and 7 changed, and one line of Step 8(a). \emph{Step 4:} $c_p=\bar z(2\log(p+1)+a)$; Lemma~\ref{A:LF-Lem6}\,(b) with
$P_Z=\mathrm{Exp}(\bar z)$ gives $P(Z_{\mu(p),k}\ge c_p,\ L^F_{\mu(p),k}>t_0\mid\mathcal F_{t_0})=e^{-c_p/\bar
z}\mathbf 1\{L_{\mu(p),k}>t_0\}\le e^{-a}(p+1)^{-2}$, and a union bound gives $P(\Omega_a^c\mid\mathcal F_{t_0})\le
Ke^{-a}\sum_{p\ge1}(p+1)^{-2}\le Ke^{-a}=\delta/3$, since $\sum_{p\ge1}(p+1)^{-2}=\pi^2/6-1<1$. \emph{Step 5:} with
$h=\bar z(2\log(1+N_t)+a)$ in place of $\eta N_t+a$, the same argument gives
\begin{multline*}
n^F_{\rm tool}\le n_{\rm tool}(t_0)+R_{\max}\\
+\frac{\bar z}{c_{\min}}\Big(2\log(1+n(t_0))+2\log(1+C_H+2\lambda s)+a\Big),
\end{multline*}
using $h\ge c_p$ for $p\le N_t$ and $\log(1+u+v)\le\log(1+u)+\log(1+v)$ for $u,v\ge0$. \emph{Step 7:}
\begin{align*}
\outreq^F&\ge\Lambda(t_0)-\frac{C_G}{\Wmax}-R_{\max}-\frac{\bar za}{c_{\min}}\\
&\quad+\Big[\frac{(\rhoK'-\beta)s}{\Wmax}-\frac{2\bar z}{c_{\min}}\log(1+C_H+2\lambda s)\Big]\\
&\ge\Lambda(t_0)-\frac{C_G}{\Wmax}-R_{\max}-\frac{\bar za}{c_{\min}}-\Gamma_*,
\end{align*}
and $\Gamma_*<\infty$ because $\rhoK'>\beta$ and the logarithm grows more slowly than $s$. In Step 8(a),
$\outreq(t_0)\ge\Lambda(t_0)$ since the logarithm is $\ge0$, and $v_\delta\ge b'$ since $a>0$ ($\delta<1\le K$) and
$\Gamma_*\ge(2\bar z/c_{\min})\log(1+C_H)\ge0$, the value at $s=0$ of the expression inside the supremum. With $\beta=1$ and
$b'\le\poolM/x_{\min}$ this is the exit bound of the proof of part (ii) of the fixed-rate case, with two constants
$C_G$, $C_H$ in place of one.
\end{remark}

\begin{lemma}[Sessions in tool calls: first moment\twin{A:FM-LemDfm}]\label{A:FM-LemDfm}
Normalized units. Under (K$_{\rm fm}$), (C), (R) and (Hi), for every real $u\ge0$,
\[
E[n_{\rm tool}(u)]\ \le\ C_Y:=n_{\rm tool}(0)+b_C\,(1+EZ),
\]
where $n_{\rm tool}(0)$ is the (deterministic) number of sessions in a tool call in the initial state. Consequently,
with $Y_m=n_{\rm tool}(m)$ at integers $m$, $\liminf_{m\to\infty}Y_m<\infty$ almost surely.
\end{lemma}

\begin{proof}
A session is in a tool call in $X(u)$ if and only if it is in a tool call $c$ with $L_c\le u<\Gamma_c$ (in $X(u)$
every event at a time $\le u$ has occurred, so a send at a time $\le u$ has happened). Either $c\in\mathcal C_0$, and
there are at most $n_{\rm tool}(0)$ such $c$, or $c\notin\mathcal C_0$ and $c$ started at a completion at time
$L_c\le u$. Hence
\[
n_{\rm tool}(u)\le n_{\rm tool}(0)+\sum_{c\in\mathcal C\setminus\mathcal C_0}\mathbf 1\{L_c\le u<L_c+Z_c\}.
\]
For $c\notin\mathcal C_0$, $L_c$ is measurable with respect to the $\sigma$-algebra generated by $U$ and by all
driving data other than $Z_c$ (Lemma~\ref{A:FM-LemS}, applied to $X$), and $Z_c$ is independent of it with law $P_Z$ ((P5),
(K$_{\rm fm}$)); by Fubini, $P(L_c\le u<L_c+Z_c)=E[\mathbf 1\{L_c\le u\}\,\bar G_>(u-L_c)]$. By Tonelli,
\[
E[n_{\rm tool}(u)]\le n_{\rm tool}(0)+E\Big[\sum_{c\notin\mathcal C_0:\ L_c\le u}\bar G_>(u-L_c)\Big].
\]
Pathwise, cover $[0,u]$ by the windows $W_i=(u-i-1,u-i]\cap[0,\infty)$, $i=0,1,\dots,\lfloor u\rfloor$. For
$i<\lfloor u\rfloor$, $W_i=(a,a+1]$ with $a=u-i-1\ge0$; for $i=\lfloor u\rfloor$, $W_i=[0,u-\lfloor u\rfloor]$, of
length $<1$. Each completion starts at most one tool call, so by Lemmas~\ref{A:UI-LemC} and~\ref{A:FM-LemC0} at most
$b_C$ indices $c$ have $L_c\in W_i$, and each of them has $u-L_c\ge i$, so $\bar G_>(u-L_c)\le\bar G_>(i)$. Hence the sum
is at most $b_C\sum_{i\ge0}\bar G_>(i)\le b_C(1+EZ)$ by Lemma~\ref{A:FM-Eq01}. This proves the bound. By Fatou's lemma,
$E[\liminf_mY_m]\le\liminf_mE[Y_m]\le C_Y<\infty$, so $\liminf_mY_m<\infty$ almost surely.
\end{proof}

\begin{proof}[Proof of Proposition~\ref{A:UI-St2}]
Normalize (Lemma~\ref{A:UI-Lem0p}): $\rhoK>\beta$. Fix $\rhoK'\in(\beta,\rhoK)$, let $\eta$ be as in
Lemma~\ref{A:UI-LemEfminf} and $v=v_{1/2}$ its constant for $\delta=1/2$.

\emph{Step U1 (reachability, uniform in the population).} Let $m\ge t_B$ be an integer, $t_1=m+1$,
$N=N_{\rm arr}(m,m+1]$, $Y_m=n_{\rm tool}(m)$, and $V(t_1)$ as in Lemma~\ref{A:UI-LemEfminf} at the time $t_1$.
\begin{itemize}[leftmargin=*,nosep]
\item \emph{Arrivals of the window.} Each of the $N$ Poisson arrivals in $(m,t_1]$ sends turn 1 in the window; turn 1
misses and carries work $c^m_1$. Its value in $V(t_1)$ plus the service it received in the window is at least $c^m_1$
(waiting at $t_1$: value $c^h_1=c^m_1$; running: owed plus received equals $c^m_1$; turn 1 completed: received $c^m_1$;
its later turns add value $\ge0$). The service delivered in the window is at most 1 ((Hi)). So these sessions
contribute at least $Nc^m_1-1$.
\item \emph{Sessions present at $m$.} At most $b_C$ of them leave in $(m,t_1]$ (a session leaves at a completion;
Lemma~\ref{A:UI-LemC} for $X$), and at most $R_{\max}$ requests run at $t_1$. Every other one is present at $t_1$ and
not running, so it is in a tool call (its next turn, not yet sent, is worth $c^m_{k+1}\ge c_{\min}$) or waiting (worth
$c^h_k\ge c_{\min}$). They contribute at least $c_{\min}(n(m)-R_{\max}-b_C)$.
\item The two groups are disjoint and every other term of $V(t_1)$ is $\ge0$:
$V(t_1)\ge Nc^m_1-1+c_{\min}(n(m)-R_{\max}-b_C)$.
\end{itemize}
A session in a tool call at $t_1$ is in the tool call it was in at $m$, or started one at a completion in $(m,t_1]$:
$n_{\rm tool}(t_1)\le Y_m+b_C$. No burst arrives in $(m,t_1]$, so $n(t_1)\le n(m)+N$. Hence
\begin{align*}
\Lambda_\eta(t_1)&\ge N\Big(\frac{c^m_1}{\Wmax}-\frac\eta{c_{\min}}\Big)\\
&\quad+n(m)\Big(\frac{c_{\min}}{\Wmax}-\frac\eta{c_{\min}}\Big)-Y_m-C_1,\\
C_1&=\frac{1+c_{\min}(R_{\max}+b_C)}{\Wmax}+b_C.
\end{align*}
Since $\eta\le c_{\min}^2/(2\Wmax)$, $\eta/c_{\min}\le c_{\min}/(2\Wmax)\le c^m_1/(2\Wmax)$ (as $c_{\min}\le
c^h_1=c^m_1$): the coefficient of $n(m)$ is $\ge0$ and that of $N$ is $\ge c^m_1/(2\Wmax)$. So, whatever $n(m)$ is,
$\Lambda_\eta(t_1)\ge Nc^m_1/(2\Wmax)-Y_m-C_1$. For an integer $k\ge0$ let
$N_0(k)=\lceil2\Wmax(v+k+C_1)/c^m_1\rceil$ and $\pi_k=P(\mathrm{Poisson}(\lambda)\ge N_0(k))>0$. On $\{Y_m\le k\}$,
$\{N\ge N_0(k)\}\subseteq A_m:=\{\Lambda_\eta(m+1)\ge v\}\in\mathcal F_{m+1}$. By Lemma~\ref{A:LF-Lem6}\,(a) with $n=0$,
applied to $X$ at $m$, $N$ is independent of $\mathcal F_m$ with law Poisson$(\lambda)$, and $\{Y_m\le
k\}\in\mathcal F_m$; so $P(A_m\mid\mathcal F_m)\ge\pi_k\mathbf 1\{Y_m\le k\}$ almost surely, for every $k$.

\emph{Step U2.} By Lemma~\ref{A:FM-LemDfm}, almost surely $\liminf_mY_m<\infty$; as $Y_m$ is integer-valued, almost
surely there is an integer $k$ with $Y_m\le k$ for infinitely many $m$.

\emph{Step U3.} For integers $m\ge t_B$ let $A''_m=A_m\cap\{\sigma_0\le m\}\in\mathcal F_{m+1}$. Since
$\{\sigma_0\le m\}\in\mathcal F_m$, $P(A''_m\mid\mathcal F_m)\ge\pi_k\mathbf 1\{\sigma_0\le m,\ Y_m\le k\}$ for every
$k$. On $\{\sigma_0<\infty\}\cap\{Y_m\le k\text{ for infinitely many }m\}$, $\sum_mP(A''_m\mid\mathcal F_m)=\infty$; by
Step U2 and $\sigma_0<\infty$ almost surely, the union over $k$ of these events has probability 1. By L\'evy's
extension of the Borel-Cantelli lemma \citep[see][Ch.~12]{williams1991probability} (filtration $(\mathcal
F_{m+1})_m$, events $A''_m\in\mathcal F_{m+1}$), $A''_m$ occurs for infinitely many $m$, almost surely. On $A''_m$,
$\Lambda_\eta(m+1)\ge v$ and $\sigma_0\le m<m+1$, with $t_0=m+1>t_B$ deterministic: $A''_m\subseteq D_{m+1}$, the event
of Lemma~\ref{A:UI-LemEfminf} at $t_0=m+1$. $\mathcal B$ is an event of the path, so
$\mathcal B\in\mathcal F_\infty=\sigma(\bigcup_t\mathcal F_t)$. By Lemma~\ref{A:UI-LemEfminf}, almost surely on
$A''_m$, $P(\mathcal B\mid\mathcal F_{m+1})\ge P(\mathcal B_{m+1}\mid\mathcal F_{m+1})\ge1/2$. By L\'evy's upward
theorem \citep[see][Ch.~14]{williams1991probability}, $P(\mathcal B\mid\mathcal F_n)\to\mathbf 1_{\mathcal B}$ almost
surely along the integers $n$. On $\{A''_m\text{ i.o.}\}$ the sequence is at least $1/2$ at infinitely many $n$, so
$\mathbf 1_{\mathcal B}\ge1/2$: $\mathcal B$ holds. Hence $P(\mathcal B)=1$. Since
$\mathcal B_n\subseteq\mathcal T_n\subseteq\mathcal T$, $P(\mathcal T)=1$; and on $\mathcal B$, $\outreq(t)\ge b'$ for
every large $t$. The constants depend on $\poolM$ and on the hit costs; the conclusion does not. No step uses (I) or a
lower bound on the rate.
\end{proof}

\begin{remark}[Explicit $C_G$, $C_H$, and a bound on $\Gamma_*$\qstatus{UREML}{; }{}\twin{A:UI-RemL}]\label{A:UI-RemL}
Theorem units; classical. Let $\theta_H>0$ be the positive root of $e^\theta=1+2\theta$ ($\theta_H\approx1.256$), and
$\theta_G>0$ the positive root of $\psi(\theta)=\lambda(E[e^{-\theta W}]-1)+\theta\rhoK'=0$, with
$W=\sum_{k\le T}c^m_k$. Then $P(H^c)\le e^{-\theta_HC_H}$ and $P(G^c)\le e^{-\theta_GC_G}$, so
$C_H=\theta_H^{-1}\log(3/\delta)$ and $C_G=\theta_G^{-1}\log(3/\delta)$ give $P(G^c)+P(H^c)\le2\delta/3$. With
$A_0=2\muhi\bar z/c_{\min}$ and $D_0=(\rhoK'-\muinf)/\Wmax$, $\Gamma_*\le A_0\log\max(1+C_H,\ 2\lambda A_0/D_0)$.
\end{remark}

\begin{proof}
(H) $f(\theta)=e^\theta-1-2\theta$ has $f(0)=0$, $f'(0)=-1$, $f''>0$ and $f\to\infty$, so it has one positive root.
For $\theta>0$, $M_s=\exp(\theta N_\Pi(s)-\lambda(e^\theta-1)s)$ is a martingale in the natural (completed) filtration of
$N_\Pi$ (independent stationary increments, $Ee^{\theta\,\mathrm{Poisson}(\lambda u)}=e^{\lambda u(e^\theta-1)}$). With
$\theta=\theta_H$, $\lambda(e^{\theta_H}-1)=2\lambda\theta_H$ and $M_s=e^{\theta_H(N_\Pi(s)-2\lambda s)}$. The path
$f_H(s)=N_\Pi(s)-2\lambda s$ decreases continuously between its upward jumps and is right-continuous, so on each
inter-jump interval the set $\{f_H>C_H\}$ is empty or left-closed at the jump time; with finitely many jumps in bounded
time, $\tau=\inf\{s:f_H(s)>C_H\}$ is attained when finite, $f_H(\tau)>C_H$, and $\tau$ is a stopping time. Optional
stopping at the bounded time $\tau\wedge T$ gives $1=E[M_{\tau\wedge T}]\ge e^{\theta_HC_H}P(\tau\le T)$; let
$T\to\infty$: $P(H^c)=P(\tau<\infty)\le e^{-\theta_HC_H}$.
(G) $W\in[c^m_1,\Wmax]$, $\psi(0)=0$, $\psi'(0)=\rhoK'-\lambda EW=\rhoK'-\rhoK<0$, $\psi''(\theta)=\lambda
E[W^2e^{-\theta W}]>0$ and $\psi(\theta)\ge\theta\rhoK'-\lambda\to\infty$; so $\psi$ has one positive root $\theta_G$.
$A$ is compound Poisson with independent stationary increments and $Ee^{-\theta A(u)}=e^{\lambda u(Ee^{-\theta W}-1)}$,
so $M'_s=\exp(-\theta_G(A(s)-\rhoK's))$ is a martingale. The path $f_G(s)=A(s)-\rhoK's$ starts at 0 and decreases
continuously between upward jumps, so $\tau'=\inf\{s:f_G(s)\le-C_G\}$ is attained when finite, with $f_G(\tau')=-C_G$
(the level is reached by the continuous decrease, not by a jump), and it is a stopping time. Optional stopping:
$1=E[M'_{\tau'\wedge T}]\ge e^{\theta_GC_G}P(\tau'\le T)$, so $P(G^c)\le P(\tau'<\infty)\le e^{-\theta_GC_G}$.
($\Gamma_*$) Let $g(s)=A_0\log(1+C_H+2\lambda s)-D_0s$, concave, $g'(s)=2\lambda A_0/(1+C_H+2\lambda s)-D_0$. If
$2\lambda A_0/D_0\le1+C_H$, then $g'\le0$ and $\sup g=g(0)=A_0\log(1+C_H)$. Otherwise the maximum is at
$1+C_H+2\lambda s^*=2\lambda A_0/D_0$, and $g(s^*)\le A_0\log(2\lambda A_0/D_0)$.
\end{proof}

\input{sections/lean/appPreempt}

\input{sections/lean/appA_lower}

\subsection{The upper side: linear growth and the conditional bound}\label{A:sec-steps}
This sub-section proves the last two steps of Table~\ref{A:tab-map}: the linear bound and the conditional bound of the
upper side.

\paragraph{Linear growth.}\label{A:sub-lin}\label{A:sub-A9}

\begin{lemma}[Tool calls are $o(t)$\twin{A:FM-LemO}]\label{A:FM-LemO}
Theorem units. Assume the rules of \modelK{} (items~5 to 10 of Definition~\ref{A:modelK}, either mode), its arrival part (items~1 and 2) with a finite initial state in the sense of item
10 of \modelK{}, total rate at most $\muhi$ along the path of $X$, the work rule (C), and fresh tool times $Z_{m,k}$
($m$ a fresh label, $k\le K$) each with law $P_Z$, $EZ<\infty$. Then almost surely $n_{\rm tool}(t)/t\to0$.
\end{lemma}

\begin{proof}
Let $\zeta(n)=\max_{m\le n,\,k\le K}Z_{m,k}$. \emph{$\zeta(n)/n\to0$ almost surely:} for $\eta>0$,
$\sum_mP(\max_kZ_{m,k}>\eta m)\le K\sum_m\bar G_>(\eta m)\le KEZ/\eta<\infty$, so by the first Borel-Cantelli lemma
(no independence needed) there is $m_\eta(\omega)$ with $\max_kZ_{m,k}\le\eta m$ for $m\ge m_\eta$; then
$\zeta(n)\le\max(\zeta(m_\eta),\eta n)$ for $n\ge m_\eta$ and $\limsup_n\zeta(n)/n\le\eta$; let $\eta\downarrow0$ along
the rationals. Since $N(t)/t\to\lambda$ almost surely and $\zeta$ is non-decreasing, $\zeta(N(t))/t\to0$ almost surely.

\emph{Count.} In $X(t)$, the sessions in a tool call are: initial or burst sessions, at most $n(0)+B$; and fresh
sessions $m$ in a tool call $(m,k)$ with $L_{m,k}\le t<L_{m,k}+Z_{m,k}$, so $m\le N(t)$ and
$t-L_{m,k}<Z_{m,k}\le h:=\zeta(N(t))$, that is $L_{m,k}\in(t-h,t]\cap[0,\infty)$. Each completion starts at most one
tool call. If $t-h\ge0$, Lemma~\ref{A:UI-LemC} (theorem units) bounds the completions in $(t-h,t]$ by
$R_{\max}+\muhi h/c_{\min}$; if $t-h<0$, the window is $[0,t]$ and Lemma~\ref{A:FM-LemC0} bounds them by
$R_{\max}+\muhi t/c_{\min}\le R_{\max}+\muhi h/c_{\min}$. So
$n_{\rm tool}(t)\le n(0)+B+R_{\max}+\muhi\,\zeta(N(t))/c_{\min}=o(t)$ almost surely.
\end{proof}

\begin{corollary}[Linear growth of the outstanding requests\qstatus{ULIN}{; }{}\twin{A:UI-St3}]\label{A:UI-St3}
Under the hypotheses of Proposition~\ref{A:UI-St2}, with (K) or (K$_{\rm fm}$), almost surely
\[
\liminf_{t\to\infty}\frac{\outreq(t)}t\ \ge\ \kappa^{(\infty)}_{\rm lin}:=\frac{\rhoK-\muinf}{\Wmax}
=\frac{\lambda-\muinf\lmiss}{\lmiss\Wmax}>0
\]
(sessions per unit time), and the same lower bound holds for $n(t)/t$ and for the number of sessions with a waiting
request divided by $t$. \emph{Pathwise part:} assume only the rules of \modelK{} (items~5 to 10 of Definition~\ref{A:modelK}) in either mode, its arrival part (items~1 and 2: Poisson epochs,
i.i.d.\ fresh turn counts independent of the epochs, finitely many bursts), a finite initial state in the sense of item
10 of \modelK{}, fresh tool times $Z_{m,k}$ ($m$ a fresh label, $k\le K$) each with one law $P_Z$ of finite mean (no
independence used), (C), (Hi) and (U$_\infty$). Then for every integer $t_0\ge0$, almost surely on $\mathcal B_{t_0}$
the three lower bounds hold. Under the hypotheses of Proposition~\ref{A:UI-St2},
$P(\bigcup_{t_0\in\mathbb N}\mathcal B_{t_0})=1$.
\end{corollary}

\begin{proof}[Proof of Corollary~\ref{A:UI-St3}]
Theorem units throughout.

(1) Under the hypotheses of Proposition~\ref{A:UI-St2}, $P(\mathcal B)=1$ (Step U3); $\mathcal B$ is a path event and
does not depend on the units.

(2) By Lemma~\ref{A:FM-LemO}, almost surely $n_{\rm tool}(t)/t\to0$. Exponential tool times have finite mean.

(3) Fix an integer $t_0\ge0$. For $t\ge t_0$ value each session present in $X(t)$ at: the work still owed at time $t$
to its running request; $c^h_k$ for a waiting request $(j,k)$ sent at a time $\le t_0$; $c^m_k$ for a waiting request
sent at a time $>t_0$; $c^m_k$ for every turn not yet sent. Call the total $V_{t_0}(t)$. Each present session is worth
at most $\Wmax$ (as in (W4)), so $n(t)\ge V_{t_0}(t)/\Wmax$.

\emph{Claim: on $\mathcal B_{t_0}$, for every $t\ge t_0$, $V_{t_0}(t)\ge V_{t_0}(t_0)+A^m(t_0,t]-\muinf(t-t_0)$, with
$A^m(t_0,t]$ the miss-valued work $\sum_{k\le T_j}c^m_k$ of the sessions (fresh and burst) arriving in $(t_0,t]$.}
Follow the events after those of $X(t_0)$ up to those of $X(t)$: these are all events at times in $(t_0,t]$, among them
every arrival in $(t_0,t]$. An arrival adds its session at value $\sum_{k\le T_j}c^m_k$ (all its turns are sent after
$t_0$; turn 1 is valued $c^m_1$, not sent or waiting). A send moves a turn from ``not sent'' ($c^m_k$) to ``waiting,
sent after $t_0$'' ($c^m_k$). The admission of a waiting request sent at a time $\le t_0$ replaces $c^h_k$ by its work
$w\in\{c^h_k,c^m_k\}$: change $\ge0$. The admission of a request sent at a time $>t_0$ replaces $c^m_k$ by its work,
which is $c^m_k$: turn 1 always misses, and a follow-up sent after $t_0$ that is admitted misses on
$\mathcal B_{t_0}\subseteq\mathcal T_{t_0}$. A completion removes an owed amount 0, and a session that leaves has no
turn not yet sent; an eviction changes nothing. Between events the owed work decreases at the total rate $\sigma$. On
$\mathcal B_{t_0}$, $\outreq(X(u))\ge b'$ for every $u\in[t_0,t)$, so (U$_\infty$) gives $\sigma(u)\le\muinf$ there,
and the service delivered in $[t_0,t)$ is at most $\muinf(t-t_0)$. This is the claim. The replacement of $\muhi$ by
$\muinf$ is allowed only on $\mathcal B_{t_0}$, where at least $b'$ requests stay outstanding.

(4) $A^m(0,t]/t\to\rhoK$ almost surely: $A^m(0,t]$ is the finite burst work plus $\sum_{l\le N(t)}W_l$, with
$W_l=\sum_{k\le T_l}c^m_k$ i.i.d.\ of mean $1/\lmiss$ and independent of the epochs, and the strong law applies to
$N(t)/t$ and to the averages of the $W_l$. So $A^m(t_0,t]/t\to\rhoK$; and $V_{t_0}(t_0)<\infty$. Hence almost surely
on $\mathcal B_{t_0}$, $\liminf_tn(t)/t\ge(\rhoK-\muinf)/\Wmax$, and with (2),
$\liminf_t\outreq(t)/t=\liminf_t(n(t)-n_{\rm tool}(t))/t\ge(\rhoK-\muinf)/\Wmax$. At most $R_{\max}$ requests run
((Inv), (H1)), so the number of sessions with a waiting request is at least $\outreq(t)-R_{\max}$ and has the same lower
bound. Take the union over $t_0\in\mathbb N$ (countably many null sets), and use (1).
\end{proof}

\paragraph{The conditional bound.}\label{A:sub-cond}\label{A:sub-A10}

\begin{proposition}[The conditional bound\qstatus{UCOND}{; }{}\twin{A:UI-St4}]\label{A:UI-St4}
Theorem units. \emph{(a) Finite-mean tool times.} Assume the hypotheses of Proposition~\ref{A:UI-St2}. Fix
$\rhoK'\in(\muinf,\rhoK)$, a deterministic $t_0>t_B$ and $\delta\in(0,1)$. Put
\[
\eta=\frac1{\muhi}\min\Big\{\frac{c_{\min}^2}{2\Wmax},\ \frac{(\rhoK'-\muinf)c_{\min}}{2\lambda\Wmax}\Big\},
\]
\[
\Lambda_\eta(t_0)=\frac{V(t_0)}{\Wmax}-n_{\rm tool}(t_0)-\frac{\muhi\eta}{c_{\min}}\,n(t_0).
\]
Let $C_G\ge0$ (work) and $C_H\ge0$ (count) satisfy $P(G^c)+P(H^c)\le2\delta/3$ for $G=\{A(s)\ge\rhoK's-C_G\
\forall s\ge0\}$ and $H=\{N_\Pi(s)\le2\lambda s+C_H\ \forall s\ge0\}$ (for instance the values of
Remark~\ref{A:UI-RemL}), let $a_\delta\ge0$ satisfy $(K/\eta)E[(Z-a_\delta)^+]\le\delta/3$, and put
\[
v_\delta=\max\Big(\frac{\poolM}{x_{\min}},b'\Big)+\frac{C_G}{\Wmax}+R_{\max}+\frac{\muhi(\eta C_H+a_\delta)}{c_{\min}}.
\]
Then almost surely on the $\mathcal F_{t_0}$-event $\{\Lambda_\eta(t_0)\ge v_\delta\}\cap\{\sigma_0<t_0\}$,
\[
P(\mathcal T_{t_0}\mid\mathcal F_{t_0})\ \ge\ P(\mathcal B_{t_0}\mid\mathcal F_{t_0})\ \ge\ 1-\delta:
\]
given $\mathcal F_{t_0}$ (the path up to $t_0$, the server's randomness $U$, and the turn counts and size vectors of the
sessions arrived by $t_0$), with probability at least $1-\delta$ no follow-up sent after $t_0$ is ever admitted with
a hit, and the outstanding requests never fall below $b'$. $v_\delta$ depends only on $\lambda$, $\rhoK'$, $\muinf$, $\muhi$,
$P_Z$, the law of $T$, $(c^m_k)$, $c_{\min}$, $R_{\max}$, $\poolM/x_{\min}$, $b'$, $K$ and $\delta$ (through $\eta$,
the chosen $C_G$, $C_H$, and $a_\delta$); not on $t_0$ or on the state.

\emph{(b) Exponential tool times.} Under (K), the same holds with
\[
\Lambda_\infty(t_0)=\frac{V(t_0)}{\Wmax}-n_{\rm tool}(t_0)-\frac{2\muhi\bar z}{c_{\min}}\log\big(1+n(t_0)\big)
\]
in place of $\Lambda_\eta(t_0)$, $a=\log(3K/\delta)$,
\[
\Gamma_*=\sup_{s\ge0}\Big[\frac{2\muhi\bar z}{c_{\min}}\log(1+C_H+2\lambda s)-\frac{(\rhoK'-\muinf)s}{\Wmax}\Big]<\infty,
\]
\[
v_\delta=\max\Big(\frac{\poolM}{x_{\min}},b'\Big)+\frac{C_G}{\Wmax}+R_{\max}+\frac{\muhi\bar za}{c_{\min}}+\Gamma_*;
\]
here $v_\delta$ depends on the tool-time law through $\bar z$ only.

Since $\Lambda_\eta(t_0)\le\outreq(t_0)$ and $\Lambda_\infty(t_0)\le\outreq(t_0)$ ((W4)), the event asks for a number of outstanding requests of
at least $v_\delta$ and more. If no session of the initial state is in a tool call, $\sigma_0=0$ and
$\{\sigma_0<t_0\}$ is the whole space.
\end{proposition}

\begin{proof}
Apply Lemma~\ref{A:UI-Lem0p} and Lemma~\ref{A:UI-LemEfminf} (part (a)) or Remark~\ref{A:UI-RemEinf} (part (b)), and
translate; normalized quantities carry a tilde. With $\rhoK'=\muhi\tilde\rho'$ and $C_G=\muhi\tilde C_G$, the
normalized event $\{\tilde A(s)\ge\tilde\rho's-\tilde C_G\ \forall s\}$ is the event $G$, and $\tilde\rho'\in
(\beta,\tilde\rho)$ is $\rhoK'\in(\muinf,\rhoK)$; $H$ and $C_H$ are counts and do not change; $\tilde C_G/\tilde
W_{\max}=C_G/\Wmax$ and $\tilde V/\tilde W_{\max}=V/\Wmax$. \emph{Part (a).} The normalized
$\tilde\eta=\min\{\tilde c_{\min}^2/(2\tilde W_{\max}),(\tilde\rho'-\beta)\tilde c_{\min}/(2\lambda\tilde W_{\max})\}$
equals $\eta$ (both are times per position: $\tilde c_{\min}^2/\tilde W_{\max}=c_{\min}^2/(\muhi\Wmax)$ and
$(\tilde\rho'-\beta)\tilde c_{\min}/\tilde W_{\max}=(\rhoK'-\muinf)c_{\min}/(\muhi\Wmax)$), and $\tilde\eta/\tilde
c_{\min}=\muhi\eta/c_{\min}$, so $\tilde\Lambda_\eta=\Lambda_\eta$ and the normalized $v_\delta$ is that of (a);
$a_\delta$ is a time and does not change. \emph{Part (b).} $2\bar z/\tilde c_{\min}=2\muhi\bar z/c_{\min}$, so the
normalized $\Lambda$ is $\Lambda_\infty$; $\bar za/\tilde c_{\min}=\muhi\bar za/c_{\min}$; and the normalized $\Gamma_*$
is that of (b), since $(\tilde\rho'-\beta)/\tilde W_{\max}=(\rhoK'-\muinf)/\Wmax$. So in both parts the normalized
$v_\delta$ and event are those of the proposition, the lemma gives $P(\mathcal B_{t_0}\mid\mathcal F_{t_0})\ge1-\delta$
on the event, and $\mathcal B_{t_0}\subseteq\mathcal T_{t_0}$.
\end{proof}

\subsection{Theorem~1\,(ii) in free mode}\label{FM:sec}

Theorem~\ref{thm:threshold-full} proves part (ii) in keep mode only. This sub-section proves its clauses (a) and (b) in
free mode, under the added hypothesis $G_2=P(T\ge2)>0$, for every server that meets the hypotheses
(Theorem~\ref{FM:thm}, Corollary~\ref{FM:cor}). The server may read turn counts and need not share its rate equally.
Clause (c) does not carry over: Proposition~\ref{FM:prop-cx} gives instances in which it fails, and
Proposition~\ref{FM:prop-c} gives the weaker bound that holds. The reason no server defeats the trap is this. Under
admission in send order without skipping, the waiting requests form an interval of the send order. That interval holds
turn 1 of every fresh session with $T\ge2$ that arrived after its first request was sent. These requests are non-final,
so the free-mode miss certificate (Lemma~\ref{A:ST-A2b}) counts them. Nothing here gives a time scale.

\paragraph{Setting, hypotheses and statements.}\label{FM:sec-stat}

\paragraph{Setting.} \ModelK{} of Definition~\ref{A:modelK} in \emph{free mode}: the item of a final turn $(j,T_j)$
is not inserted. Every other rule is unchanged. The proofs use: first come, first served admission without skipping;
LRU eviction on demand with no refresh; one item per session; (Inv), (H1), (H2), (P5), (IS); finitely many bursts, the
last at $t_B$; Poisson($\lambda$) fresh arrivals with i.i.d.\ turn counts; turn 1 of a session sent at its arrival.
The notation is that of App.~\ref{A:sub-trap}: $n$, $n_{\rm tool}$, $\outreq$, $V$, $\sigma_0$, $\mathcal C_0$, $L_c$,
$\Gamma_c$, $\Pi_t$, $\mathcal T_{t_0}$, $\mathcal T$, $\mathcal B_{t_0}$, $\mathcal B$, $S^-$, $s_i$, and the
forced-miss process $X^F=X^F_{t_0}$ of Definition~\ref{A:UI-DefXF}, built in free mode. Put $\lambda_1=\lambda(1-G_2)$
and $\lambda_2=\lambda G_2$. $N_{\rm arr}$, $N_1$ and $N_2$ count the fresh arrivals in an interval (all, those with
$T=1$, those with $T\ge2$); $\mathrm{Comp}[a,b]$ counts the completions at times in $[a,b]$. A \emph{path} is a locally
finite path (Lemma~\ref{A:LL-FactLF}) on which the Poisson epochs are distinct; this event has probability one, and
on it $N_2[a,b]\le N_2(a,b)+2$.

For a follow-up $r=(i,k+1)$ sent at $S$: $\mathcal W(S^-)$ is the set of requests waiting in $S^-$;
$\mathrm{Out}_{\rm nf}(S^-)$ is the set of non-final requests of sessions other than $i$ outstanding in $S^-$ (as in
Lemma~\ref{A:ST-A2b}); and $\mathrm{FNF}(S^-)$ is the number of requests in $\mathcal W(S^-)$ that are turn 1 of a
fresh session with $T\ge2$. Each such request is outstanding and non-final, and its session is not $i$ ($i$ is in a
tool call at $S^-$). So $\mathrm{FNF}(S^-)\le|\mathrm{Out}_{\rm nf}(S^-)|$.

\paragraph{Hypotheses.}
\begin{description}[leftmargin=0pt, itemsep=1pt, font=\normalfont\bfseries]
\item[(F1)] (K$_{\rm fm}$): \modelK{} with tool times of finite mean, Definition~\ref{A:modelK}, in free mode.
\item[(F2)] (C) and (R).
\item[(F3)] (Hi) and (U$_\infty$), with constants $\muhi$, an integer $b'\ge1$ and $\muinf\in(0,\muhi]$, each bound at
every instant of every path.
\item[(F4)] $\lambda>\muinf\lmiss$, that is $\rhoK>\muinf$.
\item[(F5)] $G_2=P(T\ge2)>0$. This hypothesis is added; keep mode does not need it.
\item[(F6)] $\poolM\ge\Emax$; hit costs $c^h_k\le c^m_k$ arbitrary; a finite deterministic initial state (IS);
finitely many bursts.
\end{description}
Neither (I), nor (Sat$^m$-1), nor any lower bound on the rate beyond what (U$_\infty$) implies is used.

\begin{theorem}[The trap above the threshold in free mode]\label{FM:thm}
Assume (F1) to (F6). Then, almost surely:
\begin{enumerate}[label=(\alph*), ref=\thetheorem(\alph*), leftmargin=*, itemsep=1pt]
\item\label{FM:thm-a} there is a finite random $t^*$ such that no follow-up sent after $t^*$ is admitted with a hit,
that is $P(\mathcal T)=1$; and $\outreq(t)\ge b'$ for every large $t$;
\item\label{FM:thm-b} $\displaystyle\liminf_{t\to\infty}\frac{\outreq(t)}t\ge\frac{\lambda-\muinf\lmiss}{\lmiss\Wmax}$,
and the same lower bound holds for $n(t)/t$ and for the number of waiting requests divided by $t$.
\end{enumerate}
Nothing bounds $t^*$ or its law.
\end{theorem}

\begin{corollary}[Theorem~\ref{thm:threshold}\,(ii)(a), (b) in free mode]\label{FM:cor}
Assume (K$_{\rm fm}$) in free mode, (C), (R), (Hi), (S$_*$), $G_2>0$, $\poolM\ge\Emax$ and $\lambda>\mustar\lmiss$.
Then, almost surely, $P(\mathcal T)=1$; $\outreq(t)\ge b'_\epsilon$ for every large $t$, for every
$\epsilon\in(0,\rhoK-\mustar)$; and
\[\liminf_{t\to\infty}\frac{\outreq(t)}t\ge\frac{\lambda-\mustar\lmiss}{\lmiss\Wmax},\]
with the same bound for $n(t)/t$ and for the number of waiting requests divided by $t$.
\end{corollary}

\begin{table*}[t]
\caption{Constants of Proposition~\ref{FM:prop-c} and Lemma~\ref{FM:lem-reach} (normalized units). $C_G$, $C_H$ and
$\bar a$ are those of Lemma~\ref{A:UI-LemEfminf} at $\delta=1/4$; $\theta_G$ as in Remark~\ref{A:UI-RemL}.}
\label{FM:tab-const}
\centering\small
\begin{tabular}{@{}ll@{}}
\toprule
Constant & Definition\\
\midrule
$\bar\eta$; $\eta$ & $\bar\eta=\min\{c_{\min}^2/(4\Wmax),\ \kappa_0c_{\min}/(8\lambda)\}$; any $\eta\in(0,\bar\eta]$\\
$\kappa_\eta$ & $\kappa_0-2\eta\lambda/c_{\min}\ \ (\ge3\kappa_0/4)$\\
$\Gamma$, $\gamma$ & $\Gamma=2\lambda_1+1/c_{\min}$, $\gamma=\kappa_0/(4\Gamma)$\\
$\epsilon$ & $\min(\kappa_0/4,\ \lambda_2\gamma/2)$\\
$C_H$, $C_G$, $\bar a$ & $C_H=\theta_H^{-1}\log12$, $C_G=\theta_G^{-1}\log12$, $(K/\eta)E(Z-\bar a)^+\le1/12$\\
$x_1$, $x_2$ & $\theta_H^{-1}\log\big(8/(1-e^{-\theta_H\epsilon})\big)$,
$\theta_L^{-1}\log\big(8/(1-e^{-\theta_L\epsilon})\big)$\\
$m_{\poolM}$ & $\lceil\poolM/x_{\min}\rceil$\\
$\ell_0$, $s_1$ & $1+2(m_{\poolM}+x_2+\epsilon+1)/\lambda_2$, $2(m_{\poolM}+x_2+1)/\lambda_2$\\
$C_7$ & $C_G/\Wmax+R_{\max}+(\eta C_H+\bar a)/c_{\min}$\\
$C_8$ & $C_7+3R_{\max}+2\lambda_1+x_1+1/c_{\min}+(\eta C_H+\bar a)/c_{\min}+2$\\
$C_9$ & $C_7+2R_{\max}+x_1+b_C+1/c_{\min}+2$\\
$v'$ & $\max\big(v_{1/4},\ m_{\poolM}+C_8+\Gamma\ell_0,\ m_{\poolM}+C_9+\Gamma s_1\big)$ ($v_{1/4}$ at this $\eta$)\\
$C_1'$ & $(1+c_{\min}(R_{\max}+b_C))/\Wmax+2b_C$\\
$N_0(k)$ & $\max\big(m_{\poolM},\lceil2\Wmax(v'+3k+C_1')/c^m_1\rceil\big)$\\
$\theta_H$, $\theta_L$ & positive roots of $e^\theta=1+2\theta$ and $e^{-\theta}=1-\theta/2$\\
$G_2$ & $P(T\ge2)$\\
\bottomrule
\end{tabular}
\end{table*}

\paragraph{The conditional bound.} Work in normalized units (Lemma~\ref{A:UI-Lem0p}): $\muhi=1$, the bound of
(U$_\infty$) is $\beta=\muinf/\muhi\in(0,1]$, $\rhoK>\beta$, and $b_C=R_{\max}+1/c_{\min}$. Counts, times, $\lambda$,
$R_{\max}$ and $\poolM/x_{\min}$ do not change. Fix $\rho'\in(\beta,\rhoK)$ and $\eta\in(0,\bar\eta]$, and take the
constants of Table~\ref{FM:tab-const} (they depend on this $\eta$). $\Lambda_\eta$ is that of
Lemma~\ref{A:UI-LemEfminf}, evaluated at this $\eta$. For an integer $m\ge t_B$ put $t_0=m+1$, $Y_m=n_{\rm tool}(m)$,
\[Q(t_0)=\frac{V(t_0)}{\Wmax}-2n_{\rm tool}(t_0)-\frac{2\eta}{c_{\min}}n(t_0)-Y_m,\]
\begin{multline*}
D'_{t_0}=\{Q(t_0)\ge v'\}\cap\{N_1(m,t_0]=0\}\\
\cap\{N_2(m,t_0]\ge m_{\poolM}\}\cap\{\sigma_0\le m\},
\end{multline*}
an $\mathcal F_{t_0}$-event, and
\[\mathcal L_{t_0}=\{\outreq(t)\ge\Lambda_\eta(t_0)-C_7+\kappa_\eta(t-t_0)\ \ \forall t>t_0\}.\]

\begin{proposition}[A conditional bound in free mode]\label{FM:prop-c}
Under (F1) to (F6), in normalized units, for every integer $m\ge t_B$ and $t_0=m+1$: almost surely on $D'_{t_0}$,
\[P(\mathcal B_{t_0}\cap\mathcal L_{t_0}\mid\mathcal F_{t_0})\ge\tfrac12.\]
\end{proposition}
The constant $1/2$ is what the proof gives; no bound $1-\delta$ is claimed. $D'_{t_0}$ is smaller than the event
$\{\Lambda_\eta(t_0)\ge v_{1/4}\}\cap\{\sigma_0<t_0\}$ of Lemma~\ref{A:UI-LemEfminf}. The next proposition shows that
the conditional bound cannot be stated on a backlog event alone.

\begin{proposition}[Clause (ii)(c) fails in free mode]\label{FM:prop-cx}
Take \modelK{} in free mode with $K=2$, $G_2>0$, every reservation and every item of size $\Emax$, $\poolM=2\Emax$,
tool times $\mathrm{Exp}(\bar z)$, and costs that meet (C). Let the server admit the head at once whenever no request
runs, admit nothing while a request runs, and serve the running request at rate $\muhi$. Let $\lambda>\muhi\lmiss$.
This instance meets (C), (R), (Hi), (Sat$^m$-1) and (S$_*$) with $\mustar=\muhi$ and $b_\epsilon=b'_\epsilon=1$. Let
$\Lambda$ be the functional of Theorem~\ref{thm:threshold-full}\,(ii)(c). Then for every $v$ there are a finite initial
state and a deterministic $t_0>t_B=0$ such that $\{\Lambda(t_0)\ge v\}\cap\{\sigma_0<t_0\}$ contains an
$\mathcal F_{t_0}$-event $A$ with $P(A)>0$ on which, almost surely,
\[P(\mathcal T_{t_0}\mid\mathcal F_{t_0})\le\frac{\lambda G_2\bar z}{1+\lambda G_2\bar z}.\]
Hence for $\delta<1/(1+\lambda G_2\bar z)$ no $v_\delta$ makes clause (ii)(c) hold in this instance.
\end{proposition}

\begin{remark}[The case $G_2=0$, and what (a) does not say]\label{FM:rem}
For $G_2=0$ the present extension makes no claim. The fixed-speed case is covered separately after Corollary~\ref{A:TH1-CorS}. A follow-up that is never admitted is not a hit
(App.~\ref{A:sub-trap}), so the first claim of (a) holds vacuously for follow-ups that are never sent or never
admitted. The content about the server's progress is in the claims on $\outreq$, which say that the backlog grows at
least linearly; they say nothing about throughput.
\end{remark}

\paragraph{Lemmas and proofs.}\label{FM:sec-proofs}

\begin{lemma}[Bounds for a Poisson count]\label{FM:lem-lund}
Let $P$ be a Poisson process of rate $\nu>0$; let $\theta_H>0$ solve $e^{\theta}=1+2\theta$ and $\theta_L>0$ solve
$e^{-\theta}=1-\theta/2$. For $x\ge0$,
\begin{align*}
P\big(\exists s\ge0:\ P(0,s]-2\nu s>x\big)&\le e^{-\theta_Hx},\\
P\big(\exists s\ge0:\ P(0,s]-\tfrac\nu2s<-x\big)&\le e^{-\theta_Lx}.
\end{align*}
\end{lemma}

\begin{proof}
$M^\theta_s=\exp(\theta P(0,s]-\nu s(e^\theta-1))$ is a right-continuous martingale. \emph{Upper.} With
$\theta=\theta_H$, $\nu(e^\theta-1)=2\nu\theta$, so $M_s=e^{\theta X_s}$ with $X_s=P(0,s]-2\nu s$. Let
$\tau=\inf\{s:X_s>x\}$. $X$ decreases between jumps, so it exceeds $x$ only by a jump, and $X_\tau>x$ on
$\{\tau<\infty\}$. Optional stopping at $\tau\wedge t$ gives $1=EM_{\tau\wedge t}\ge e^{\theta x}P(\tau\le t)$; let
$t\to\infty$. \emph{Lower.} With $\theta=-\theta_L$, $\nu(e^{-\theta_L}-1)=-\nu\theta_L/2$, so
$M_s=e^{-\theta_LX_s}$ with $X_s=P(0,s]-\nu s/2$. Let $\tau=\inf\{s:X_s\le-x\}$. $X$ jumps only upward and decreases
continuously, so $X_\tau=-x$ on $\{\tau<\infty\}$, and $1\ge e^{\theta_Lx}P(\tau\le t)$. The event in the claim lies in
$\{\tau<\infty\}$.
\end{proof}

\begin{lemma}[Arrival windows after $t_0$]\label{FM:lem-win}
Fix a deterministic $t_0>t_B$, $\epsilon>0$, $x_1,x_2\ge0$, and put $u_i=t_0+i$. Let
\begin{align*}
J^{\uparrow}&=\{N_1(u_i,u_i+s]\le2\lambda_1s+x_1+\epsilon i\ \ \forall i,s\ge0\},\\
J^{\downarrow}&=\{N_2(u_i,u_i+s]\ge\tfrac{\lambda_2}2s-x_2-\epsilon i\ \ \forall i,s\ge0\}.
\end{align*}
\begin{enumerate}[label=(\roman*), ref=\thetheorem(\roman*), leftmargin=*, itemsep=1pt]
\item\label{FM:lem-win-i} Almost surely, $P(J^{\uparrow c}\mid\mathcal F_{t_0})\le e^{-\theta_Hx_1}/(1-e^{-\theta_H
\epsilon})$ and $P(J^{\downarrow c}\mid\mathcal F_{t_0})\le e^{-\theta_Lx_2}/(1-e^{-\theta_L\epsilon})$. If
$\lambda_1=0$, $J^\uparrow$ is sure.
\item\label{FM:lem-win-ii} On $J^\uparrow\cap J^\downarrow$, for reals $t_0<a_1<a_2$ with $\ell=a_2-a_1$:
$N_1[a_1,a_2]\le2\lambda_1(\ell+1)+x_1+\epsilon(a_1-t_0)$ and $N_2(a_1,a_2)\ge\frac{\lambda_2}2(\ell-1)-x_2-\epsilon
(a_1-t_0+1)-1$. Also $N_1(t_0,t_0+s]\le2\lambda_1s+x_1$ and $N_2(t_0,t_0+s)\ge\frac{\lambda_2}2s-x_2-1$ for $s\ge0$.
\end{enumerate}
\end{lemma}

\begin{proof}
(i) Both events are functions of $\Pi_{t_0}$, since no burst comes after $t_0$. By Lemma~\ref{A:LF-Lem6}\,(a) with
$n=0$, their conditional probabilities given $\mathcal F_{t_0}$ are the probabilities computed for $\Pi$. In $\Pi$ the
points with $T=1$ and with $T\ge2$ form independent Poisson processes of rates $\lambda_1$ and $\lambda_2$ (the marks
are i.i.d.\ and independent of the epochs), and their shifts by $u_i$ are Poisson. Lemma~\ref{FM:lem-lund} with
$x=x_1+\epsilon i$ (resp.\ $x_2+\epsilon i$) and a union bound over $i$ give the geometric sums.
(ii) \emph{Upper:} $i=\lceil a_1-t_0\rceil-1\ge0$ gives $u_i<a_1\le u_i+1$, so $[a_1,a_2]\subseteq(u_i,a_2]$,
$a_2-u_i<\ell+1$ and $i\le a_1-t_0$. \emph{Lower:} $i=\lceil a_1-t_0\rceil\ge1$ gives $a_1\le u_i<a_1+1$ and
$i<a_1-t_0+1$. If $a_2\le u_i$, then $\ell<1$ and the bound is negative. Otherwise $(u_i,a_2)\subseteq(a_1,a_2)$ and
$N_2(u_i,a_2)\ge N_2(u_i,a_2]-1\ge\frac{\lambda_2}2(a_2-u_i)-x_2-\epsilon i-1$, with $a_2-u_i>\ell-1$. The last two
claims are the case $i=0$.
\end{proof}

\begin{lemma}[The waiting set]\label{FM:lem-wait}
Let $Y$ be $X$ or $X^F_{t_0}$. On a path, let $r=(i,k+1)$ be a follow-up sent at $S$, let some request wait in $S^-$,
and let $h$ be the head (the first waiting request in the send order $\prec$), sent at $S_h$.
\begin{enumerate}[label=(\alph*), ref=\thetheorem(\alph*), leftmargin=*, itemsep=1pt]
\item\label{FM:lem-wait-a} $\mathcal W(S^-)=\{q:h\preceq q\prec r\}$. Every fresh session that arrives at a time in
$(S_h,S)$ has its turn 1 in $\mathcal W(S^-)$. Hence $\mathrm{FNF}(S^-)\ge N_2(S_h,S)$.
\item\label{FM:lem-wait-b} If $S_h>\max(t_B,\sigma_0)$, then, with $Y(S_h-)$ the state after all events at times
$<S_h$,
\begin{multline*}
|\mathcal W(S^-)|\le N_{\rm arr}[S_h,S]+\mathrm{Comp}[S_h,S]\\
+n_{\rm tool}(Y(S_h-)).
\end{multline*}
\end{enumerate}
\end{lemma}

\begin{proof}
(a) $\prec$ is the order of sends, and all events are totally ordered, at equal times by the fixed tie rule
(Definition~\ref{A:modelK}). $Y$ admits only the head (for $X^F$, by Lemma~\ref{A:UI-LemT}\,(iv)), so admissions occur
in the order $\prec$ (Step 1 of the proof of Lemma~\ref{A:ST-A1}). A request waiting in $S^-$ was sent before $r$, so
it is $\prec r$, and it is $\succeq h$ by the definition of the head. Conversely, let $h\preceq q\prec r$. Then $q$ was
sent before $r$, so it is present in $S^-$. It has not been admitted, since it would have been admitted after $h$, and
$h$ waits. So $q$ waits. Now let a fresh session arrive at $u\in(S_h,S)$. Its turn 1 is sent at $u$; as
$S_h<u<S$, it is sent after $h$ and before $r$ whatever the tie rule, so it waits in $S^-$. Its session is not $i$, and
if its $T\ge2$ the request is non-final. Distinct sessions give distinct requests.
(b) Every $q\in\mathcal W(S^-)$ is sent at a time $S_q\in[S_h,S]$. Three cases exhaust $q$. \emph{Turn 1 of a fresh
session:} it arrives in $[S_h,S]$, and is counted by $N_{\rm arr}[S_h,S]$. \emph{Turn 1 of a burst session, or a
request of the initial state:} impossible, since the first is sent at a time $\le t_B<S_h$ and the second precedes in
$\prec$ every later send (Definition~\ref{A:modelK}), so it would be $\prec h$. \emph{A follow-up $q=(j,k'+1)$:} a
follow-up that ends a tool call of $\mathcal C_0$ is sent at a time $\le\sigma_0<S_h$, so the previous turn of $q$
completed at an event $L_{j,k'}\le S_q$. If $L_{j,k'}\in[S_h,S]$, map $q$ to that completion; the map is injective
(a completion starts at most one tool call), so these $q$ number at most $\mathrm{Comp}[S_h,S]$. If $L_{j,k'}<S_h$,
then in $Y(S_h-)$ that completion has occurred and the send of $q$ (at $S_q\ge S_h$) has not, so $j$ is in a tool call
there; distinct such $q$ belong to distinct sessions (one outstanding request per
session), so they number at most $n_{\rm tool}(Y(S_h-))$.
\end{proof}

\begin{lemma}[The coupling in free mode]\label{FM:lem-coup}
Fix a deterministic $t_0$ and let $X^F=X^F_{t_0}$, built in free mode. Let $E^{\rm free}_{t_0}$ be the event: every
follow-up $r=(i,k+1)$ of $X^F$ sent at a time $S>t_0$ has its previous completion at an event of the process, and
$x_{\min}|\mathrm{Out}^F_{\rm nf}(S^-)|+s_i>\poolM$. Then on $E^{\rm free}_{t_0}$ and on locally finite paths,
$X=X^F$ event by event; in particular no follow-up of $X$ sent after $t_0$ is admitted with a hit.
\end{lemma}

\begin{proof}
Both processes are built with the rate rule $\sigma''$ and the truncated admission rule (App.~\ref{A:sub-A2}): $X$ by
Lemma~\ref{A:UI-LemT}\,(iii), with the declaration rule that declares nothing, and $X^F$ with $\phi_{t_0}$. Both are in
free mode. On a locally finite path the events of each process form a sequence indexed by $\{0,1,2,\dots\}$. Let
$P(m)$ say that the first $m$ events of $X$ and $X^F$ agree, with the same times, kinds, sessions,
requests, hit decisions, evicted items and revealed data. $P(0)$ holds: both start from the same initial state.
Assume $P(m)$. Then both have the same history and hence the same state. The next arrival is driving data, the same in
both. The ends of the tool calls in progress are the same set with the same lengths. The candidate completion is the
same, since $\sigma''$ is the same function of the same history and the remaining works agree. The candidate admission
is the same function of the history and $U$. If it is not a follow-up sent after $t_0$, $\phi_{t_0}$ declares
nothing, and the legality test reads the same state, so it is legal in both or in neither. If it is a follow-up $r$
sent after $t_0$ and legal for $X$, it is legal for $X^F$: the test reads the same state, and the own item of $r$, if
resident, leaves the idle set in both (removed at a hit in $X$, discarded in $X^F$), so LRU prescribes the same
evictions. If it is illegal for $X$, it is not the next event of $X$ (every event of $X$ obeys
Definition~\ref{A:modelK}), so an object common to both processes precedes it, as in the proof of
Lemma~\ref{A:UI-LemT}\,(iii). So the $(m+1)$-th event is the same object in both, at the same time. An arrival, a
send or a completion has the same effect in both; in particular a completion inserts an item in both or in neither,
since finality is read from $T_j$. It remains to treat the admission of a follow-up $r=(i,k+1)$ sent at $S>t_0$. Its
send precedes its admission, so $S^-$ is among the agreed events: $\mathrm{Out}_{\rm nf}(S^-)=\mathrm{Out}^F_{\rm
nf}(S^-)$ and $s_i$ is the same. On $E^{\rm free}_{t_0}$, the previous completion of $r$ is an event, so $r$ is in the
scope of Lemma~\ref{A:ST-A2b}, which holds for every server of Definition~\ref{A:modelK}, in either mode, on every path.
Take the lower bound $x_{\min}$ on every item size, known at every send by (H2). Then $x_{\min}|\mathrm{Out}_{\rm
nf}(S^-)|+s_i>\poolM$, and the free-mode clause of Lemma~\ref{A:ST-A2b} gives that $r$ misses in $X$. So the item of
$i$ is not resident at the admission in $X$, hence not in $X^F$ (same pool); the discard in $X^F$ is void; both evict
by the same rule and give $r$ the work $c^m_{k+1}$. This is $P(m+1)$. By induction $X=X^F$, and in $X^F$ every
follow-up sent after $t_0$ that is admitted is declared a miss.
\end{proof}
The free clause of Lemma~\ref{A:ST-A2b} needs only (H2), admission without skipping, and that the previous completion
of $r$ is an event. Lemma~\ref{FM:lem-coup} uses nothing else about the mode.

\paragraph{Steps 1 to 8 of Lemma~\ref{A:UI-LemEfminf} in free mode.} Steps 1 to 8 of the proof of
Lemma~\ref{A:UI-LemEfminf} do not use the retention mode. The mode could enter only in Step 2, where an eviction
changes no work owed and a completion removes owed work 0; both hold in free mode. Keep mode enters only in Step 9,
through Lemma~\ref{A:UI-LemCpp}. The lemmas they use (Lemmas~\ref{A:UI-LemT}, \ref{A:UI-LemA}, \ref{A:UI-LemC},
\ref{A:LL-FactTC}, \ref{A:LF-Lem6}\,(a)) do not read the mode either. Nor do Lemma~\ref{A:FM-LemDfm} (with
Lemma~\ref{A:FM-LemS}, which it uses), Step U1 of the proof of Proposition~\ref{A:UI-St2}, and
Definition~\ref{A:UI-DefXF} of $X^F$: their proofs were read, and none uses the retention mode. Those in App.~\ref{A:sub-trap} are printed under its blanket keep-mode assumption; their proofs hold as written in free mode. The constant $\eta$ enters Steps 1 to 8 only in
Step 4 (through $a$, for any $\eta>0$), in Step 7 (which needs $\eta\le(\rho'-\beta)c_{\min}/(2\lambda\Wmax)$) and in
$v_\delta$ (evaluated at the chosen $\eta$). Step U1 of the proof of Proposition~\ref{A:UI-St2} needs
$\eta\le c_{\min}^2/(2\Wmax)$. So Steps 1 to 8 and Step U1 hold for every $\eta\in(0,\bar\eta]$, with $\bar\eta$ of
Table~\ref{FM:tab-const}, and with $v_\delta$ and $a_\delta$ evaluated at that $\eta$.

\paragraph{Proof of Proposition~\ref{FM:prop-c}.} $Q(t_0)\le\Lambda_\eta(t_0)$, $v'\ge v_{1/4}$ and $\sigma_0\le
m<t_0$, so $D'_{t_0}$ lies in the event $D_{t_0}$ of Lemma~\ref{A:UI-LemEfminf} at $\delta=1/4$. Let
$E=D'_{t_0}\cap G_{t_0}\cap H_{t_0}\cap\Omega_a\cap J^\uparrow\cap J^\downarrow$, with $G_{t_0}$, $H_{t_0}$ and
$\Omega_a$ of Steps 3 and 4 of that proof at $\delta=1/4$, and $J^\uparrow$, $J^\downarrow$ of
Lemma~\ref{FM:lem-win} with the $\epsilon$, $x_1$, $x_2$ of Table~\ref{FM:tab-const}.

\emph{Step A.} On $E$, every event state of $X^F$ current at a time $t>t_0$ satisfies: $\outreq^F\ge b'$ (Step 8(e));
$\outreq^F\ge\Lambda_\eta(t_0)-C_7+\kappa_\eta(t-t_0)$ (the first inequality of Step 7, valid at every $t>t_0$ since
Step 8(e) gives the hypothesis of Step 6 for every $t$); and $n^F_{\rm tool}$ obeys \eqref{A:UI-S5}.

\emph{Step B (the certificate at every send).} Take a path in $E$ and a follow-up $r$ of $X^F$ sent at $S>t_0$; put
$s=S-t_0$. By Step A and since at most $R_{\max}$ requests run (Lemma~\ref{A:UI-LemT}\,(iv)),
$|\mathcal W(S^-)|\ge\Lambda_\eta(t_0)-C_7-R_{\max}+\kappa_\eta s\ge1$, as $v'\ge m_{\poolM}+C_8\ge1+C_7+R_{\max}$. So
a head $h$ exists, sent at $S_h$. We show $\mathrm{FNF}(S^-)\ge m_{\poolM}$ in three cases.

\emph{Case A: $S_h\le m$.} Every fresh arrival in $(m,t_0]$ lies in $(S_h,S)$, so it waits in $S^-$
(Lemma~\ref{FM:lem-wait}\,(a)); on $D'_{t_0}$ at least $m_{\poolM}$ of them have $T\ge2$.

\emph{Case B1: $m<S_h\le t_0$.} Then $S_h>\max(t_B,\sigma_0)$ and Lemma~\ref{FM:lem-wait}\,(b) applies. On $D'_{t_0}$,
$N_1(m,t_0]=0$, so $N_1[S_h,S]=N_1(t_0,S]\le2\lambda_1s+x_1$ (Lemma~\ref{FM:lem-win}). $N_2[S_h,S]\le N_2(S_h,S)+2$.
$\mathrm{Comp}[S_h,S]\le R_{\max}+(s+1)/c_{\min}$ (Lemma~\ref{A:UI-LemC} on $(m,S]$; for $X^F$ via
Lemma~\ref{A:UI-LemT}\,(iv)). $n_{\rm tool}(X^F(S_h-))\le
Y_m+b_C$: a session in a tool call there has $L_c\le m<\Gamma_c$, and is counted in $Y_m$ (Lemmas~\ref{A:LL-FactTC}
and~\ref{A:UI-LemA}), or has $L_c\in(m,m+1]$, and such starts number at most $b_C$ (Lemma~\ref{A:UI-LemC}). With
Lemma~\ref{FM:lem-wait},
\begin{align*}
\mathrm{FNF}(S^-)&\ge|\mathcal W|-N_1[S_h,S]-\mathrm{Comp}[S_h,S]\\
&\quad-n_{\rm tool}(X^F(S_h-))-2\\
&\ge\Lambda_\eta(t_0)-Y_m-C_9+(\kappa_\eta-\Gamma)s.
\end{align*}
Also $\mathrm{FNF}(S^-)\ge N_2(t_0,S)\ge\frac{\lambda_2}2s-x_2-1$ (Lemma~\ref{FM:lem-wait}\,(a), as $S_h\le t_0$;
Lemma~\ref{FM:lem-win}). If $s\ge s_1$, the second bound is $\ge m_{\poolM}$. If $s<s_1$, the first is $\ge
Q(t_0)-C_9-\Gamma s_1\ge m_{\poolM}$, since $\Lambda_\eta(t_0)-Y_m\ge Q(t_0)$ and $\kappa_\eta s\ge0$.

\emph{Case B2: $S_h>t_0$.} Put $a=S_h-t_0\in(0,s]$ and $\ell=S-S_h$. Lemma~\ref{FM:lem-win} gives
$N_1[S_h,S]\le2\lambda_1(\ell+1)+x_1+\epsilon a$. Lemma~\ref{A:UI-LemC} on $(S_h-1,S]$ (an interval after $m$, as $S_h-1>m\ge0$) gives
$\mathrm{Comp}[S_h,S]\le R_{\max}+(\ell+1)/c_{\min}$. $X^F(S_h-)$ is current at $S_h>t_0$, so by \eqref{A:UI-S5}
$n_{\rm tool}\le n_{\rm tool}(t_0)+R_{\max}+(\eta n(t_0)+\eta(2\lambda a+C_H)+\bar a)/c_{\min}$. With
Lemma~\ref{FM:lem-wait} and Step A,
\begin{multline*}
\mathrm{FNF}(S^-)\ge\Big[\Lambda_\eta(t_0)-n_{\rm tool}(t_0)-\tfrac{\eta}{c_{\min}}n(t_0)\Big]-C_8\\
+\kappa_\eta s-\Big(\epsilon+\tfrac{2\eta\lambda}{c_{\min}}\Big)a-\Gamma\ell.\qquad(\ast)
\end{multline*}
Also, by Lemmas~\ref{FM:lem-wait}\,(a) and~\ref{FM:lem-win},
$\mathrm{FNF}(S^-)\ge N_2(S_h,S)\ge\frac{\lambda_2}2(\ell-1)-x_2-\epsilon-1-\epsilon s$ $(\ast\ast)$. If
$\ell\ge\ell_0+\gamma s$: since $\epsilon\le\lambda_2\gamma/2$, $(\ast\ast)\ge\frac{\lambda_2}2(\ell_0-1)-x_2-\epsilon-1
=m_{\poolM}$. If $\ell<\ell_0+\gamma s$: $a\le s$, $\epsilon\le\kappa_0/4$, $2\eta\lambda/c_{\min}\le\kappa_0/4$,
$\kappa_\eta\ge3\kappa_0/4$ and $\Gamma\gamma=\kappa_0/4$ give $\kappa_\eta s-(\epsilon+2\eta\lambda/c_{\min})a-\Gamma
\ell\ge-\Gamma\ell_0$; the bracket is $\ge Q(t_0)$; so $(\ast)\ge Q(t_0)-C_8-\Gamma\ell_0\ge m_{\poolM}$.

In every case, as $\mathrm{FNF}(S^-)\le|\mathrm{Out}^F_{\rm nf}(S^-)|$,
$x_{\min}|\mathrm{Out}^F_{\rm nf}(S^-)|+s_i\ge x_{\min}\mathrm{FNF}(S^-)+s_i\ge x_{\min}m_{\poolM}+s_i>\poolM$, since $s_i\ge x_{\min}>0$
by (H2). The previous completion of $r$ is an event, since $S>t_0>\sigma_0$. So $E\subseteq E^{\rm free}_{t_0}$.

\emph{Step C.} On $E$, Lemma~\ref{FM:lem-coup} gives $X=X^F$, so $\mathcal T_{t_0}$ holds. Also $\outreq(t_0)\ge
\Lambda_\eta(t_0)\ge b'$, and for $t>t_0$ the state $X(t)=X^F(t)$ is current at $t$, so Step A gives $\outreq(t)\ge
b'$ and $\mathcal L_{t_0}$. So $E\subseteq\mathcal B_{t_0}\cap\mathcal L_{t_0}$ up to a null set. As $D'_{t_0}\in
\mathcal F_{t_0}$, almost surely on $D'_{t_0}$ the conditional probability of $(\mathcal B_{t_0}\cap\mathcal
L_{t_0})^c$ is at most $P(G^c_{t_0}\mid\mathcal F_{t_0})+P(H^c_{t_0}\mid\mathcal F_{t_0})+P(\Omega_a^c\mid\mathcal
F_{t_0})+P(J^{\uparrow c}\mid\mathcal F_{t_0})+P(J^{\downarrow c}\mid\mathcal F_{t_0})\le\frac16+\frac1{12}+\frac18+
\frac18=\frac12$, by Steps 3 and 4 of Lemma~\ref{A:UI-LemEfminf} at $\delta=1/4$ and Lemma~\ref{FM:lem-win}\,(i)
with the choice of $x_1$ and $x_2$. \qed

\begin{lemma}[Reachability]\label{FM:lem-reach}
For integers $m\ge t_B$ and $k\ge0$, almost surely on $\{Y_m\le k\}\cap\{\sigma_0\le m\}$,
\begin{multline*}
P(D'_{m+1}\mid\mathcal F_m)\ge\pi_k\\
=e^{-\lambda_1}\,P\big(\mathrm{Poisson}(\lambda_2)\ge N_0(k)\big)>0,
\end{multline*}
with $N_0(k)$ and $C_1'$ of Table~\ref{FM:tab-const}.
\end{lemma}

\begin{proof}
Let $N=N_{\rm arr}(m,m+1]$ and $t_1=m+1$. Step U1 of the proof of Proposition~\ref{A:UI-St2} gives $V(t_1)\ge
Nc^m_1-1+c_{\min}(n(m)-R_{\max}-b_C)$, $n_{\rm tool}(t_1)\le Y_m+b_C$ and $n(t_1)\le n(m)+N$. Hence
\begin{multline*}
Q(t_1)\ge N\Big(\frac{c^m_1}{\Wmax}-\frac{2\eta}{c_{\min}}\Big)\\
+n(m)\Big(\frac{c_{\min}}{\Wmax}-\frac{2\eta}{c_{\min}}\Big)-3Y_m-C_1'.
\end{multline*}
As $\eta\le c_{\min}^2/(4\Wmax)$ and $c_{\min}\le c^h_1=c^m_1$, $2\eta/c_{\min}\le c_{\min}/(2\Wmax)\le c^m_1/(2\Wmax)$,
so $Q(t_1)\ge Nc^m_1/(2\Wmax)-3Y_m-C_1'$. On $\{Y_m\le k\}\cap\{\sigma_0\le m\}$, the event $\{N_1(m,t_1]=0,\
N_2(m,t_1]\ge N_0(k)\}$ lies in $D'_{t_1}$. By Lemma~\ref{A:LF-Lem6}\,(a) with $n=0$ at the deterministic time $m$,
$\Pi_m$ is independent of $\mathcal F_m$, and its counts with $T=1$ and with $T\ge2$ in $(0,1]$ are independent
Poisson($\lambda_1$) and Poisson($\lambda_2$). $\pi_k>0$ because $\lambda_2>0$ by (F5).
\end{proof}

\paragraph{Proof of Theorem~\ref{FM:thm}.} Work in normalized units; fix $\rho'\in(\beta,\rhoK)$ and
$\eta\in(0,\bar\eta]$. Let $\mathcal B^{\rm lin}=\bigcup_m\big(\mathcal B_m\cap\{\liminf_t\outreq(t)/t\ge\kappa_\eta
\}\big)$, an event of $\mathcal F_\infty$ (paragraph ``Measurability'' below). On $\mathcal L_{t_0}$,
$\liminf_t\outreq(t)/t\ge\kappa_\eta$, so $\mathcal B_{m+1}\cap\mathcal L_{m+1}\subseteq\mathcal B^{\rm lin}$. By
Proposition~\ref{FM:prop-c} and Lemma~\ref{FM:lem-reach}, almost surely on $\{Y_m\le k\}\cap\{\sigma_0\le m\}$, for an
integer $m\ge t_B$,
\begin{align*}
&P(\mathcal B^{\rm lin}\mid\mathcal F_m)\\
&\ge E\big[\mathbf 1_{D'_{m+1}}P(\mathcal B_{m+1}\cap\mathcal L_{m+1}\mid\mathcal F_{m+1})\,\big|\,\mathcal F_m\big]\\
&\ge\tfrac12P(D'_{m+1}\mid\mathcal F_m)\ge\tfrac{\pi_k}2.
\end{align*}
By Lemma~\ref{A:FM-LemDfm}, almost surely there is an integer $k$ with $Y_m\le k$ for infinitely many $m$; and
$\sigma_0<\infty$ almost surely. Taking the union over $k\in\mathbb N$ (countably many null sets), almost surely
$P(\mathcal B^{\rm lin}\mid\mathcal F_m)\ge\pi_k/2$ for infinitely many $m$, for some random $k$. By L\'evy's upward
theorem $P(\mathcal B^{\rm lin}\mid\mathcal F_m)\to\mathbf 1_{\mathcal B^{\rm lin}}$ almost surely. Hence
$\mathbf 1_{\mathcal B^{\rm lin}}\ge\pi_k/2>0$: $\mathcal B^{\rm lin}$ holds almost surely. Since $\mathcal B^{\rm
lin}\subseteq\mathcal B\subseteq\mathcal T$ and $\outreq(t)\ge b'$ eventually on $\mathcal B$, (a) follows. For (b),
$\kappa_\eta=(\rho'-\beta)/\Wmax-2\eta\lambda/c_{\min}$. Take countable sequences $\rho'\uparrow\rhoK$ and
$\eta\downarrow0$, each admissible, and intersect: $\liminf_t\outreq(t)/t\ge(\rhoK-\beta)/\Wmax$ in normalized units,
which is $(\rhoK-\muinf)/\Wmax=(\lambda-\muinf\lmiss)/(\lmiss\Wmax)$ in the units of the theorem. Finally
$n\ge\outreq$, and the number of waiting requests is at least $\outreq-R_{\max}$. \qed

\paragraph{Proof of Corollary~\ref{FM:cor}.} For $\epsilon\in(0,\rhoK-\mustar)$, (S$_*$) and (Hi) give
(U$_\infty$) with $b'=\max(1,b'_\epsilon)$ and $\muinf(\epsilon)=\min(\mustar+\epsilon,\muhi)\in(0,\muhi]$, and
$\rhoK>\mustar+\epsilon\ge\muinf(\epsilon)$. So Theorem~\ref{FM:thm} holds for each such $\epsilon$. Intersect over a
sequence $\epsilon_j\downarrow0$: $\liminf_t\outreq(t)/t\ge(\lambda-(\mustar+\epsilon_j)\lmiss)/(\lmiss\Wmax)$ for
every $j$, which gives the bound, and likewise for $n(t)/t$ and the waiting requests. The bound is positive, so
$\outreq(t)\to\infty$ and $\outreq(t)\ge b'_\epsilon$ eventually for every $\epsilon>0$. \qed

\paragraph{Proof of Proposition~\ref{FM:prop-cx}.} \emph{Hypotheses.} The server is non-anticipating, its total rate
is $\muhi$ while a request runs and 0 otherwise, so (R) and (Hi) hold; while a request runs,
$\sigmam\ge\sigma=\muhi$, so (Sat$^m$-1) and (S$_*$) hold with $\mustar=\muhi$ and $b_\epsilon=b'_\epsilon=1$. Its
admissions are legal: when no request runs, the idle items can be evicted, and $\Emax\le\poolM$.

\emph{Initial state and event.} Fix $\vartheta>0$ and an integer $n\ge1$. Session $i$ with $T_i=2$ runs turn 1 with
remaining work $\vartheta$; after it in $\prec$ wait $n$ requests, each turn 1 of a session with $T=1$. There is no
idle item and no tool call in progress, so $\sigma_0=0$; there is no burst, so $t_B=0$. Turn 1 of $i$ completes at
$\vartheta/\muhi$ and inserts the item of $i$. Fix a deterministic $t_0\in(\vartheta/\muhi,(\vartheta+c^m_1)/\muhi)$,
and let $A\in\mathcal F_{t_0}$ be the event that $i$ is in its tool call at $t_0$ and no fresh session arrives in
$(0,t_0]$. Then $P(A)=e^{-(t_0-\vartheta/\muhi)/\bar z}e^{-\lambda t_0}>0$, for every $n$.

\emph{The backlog on $A$.} The first waiting request is admitted at $\vartheta/\muhi$ and has received less than
$c^m_1$ by $t_0$, so all $n$ sessions are present at $t_0$; each owes $c^h_1=c^m_1$ except the running one. So
$V(t_0)\ge(n-1)c^m_1$, $n_{\rm tool}(t_0)=1$ and $n(t_0)=n+1$. The $\eta$ of (ii)(c) gives
$\muhi\eta/c_{\min}\le c_{\min}/(2\Wmax)\le c^m_1/(2\Wmax)$. Hence $\Lambda(t_0)\ge(n-3)c^m_1/(2\Wmax)-1$, which exceeds
$v$ for $n$ large. So $A\subseteq\{\Lambda(t_0)\ge v\}\cap\{\sigma_0<t_0\}$ for $n$ large.

\emph{A hit.} Let $R$ be the residual of the tool call of $i$ at $t_0$, $S=t_0+R$ the send of $r=(i,2)$, and
$\mathcal N$ the event that no fresh session with $T\ge2$ arrives in $(t_0,S)$. On $A\cap\mathcal N$, up to a null
set, every request admitted before $r$ is turn 1 of a session with $T=1$: the requests $\prec r$ are the initial ones
and the fresh arrivals in $(t_0,S)$. Each is admitted when no request runs; the pool then holds only the item of $i$,
since a completion of a final turn inserts nothing in free mode; the new reservation $\Emax$ fits beside it in
$\poolM=2\Emax$, and nothing is evicted. The requests $\prec r$ are finitely many with finite works, served at rate
$\muhi$, so $r$ is admitted, and the item of $i$ is then resident: $r$ hits, and $\mathcal T_{t_0}$ fails. By
Lemma~\ref{A:LF-Lem6}\,(a) with $n=1$ at the deterministic $t_0$, on $A$, given $\mathcal F_{t_0}$, $R$ is
$\mathrm{Exp}(\bar z)$ and independent of $\Pi_{t_0}$, so $P(\mathcal N\mid\mathcal F_{t_0})=E[e^{-\lambda G_2R}]=
1/(1+\lambda G_2\bar z)$. Hence $P(\mathcal T_{t_0}\mid\mathcal F_{t_0})\le\lambda G_2\bar z/(1+\lambda G_2\bar z)$ on
$A$. In keep mode the same instance misses as soon as one request with $T=1$ completes during the tool call of $i$: its
item is newer than that of $i$, and the pool has room for one idle item only. \qed

\paragraph{Measurability.}\label{FM:sec-meas}

On a path, $u\mapsto X(u)$ is right-continuous and piecewise constant, and $\outreq(X(q))$ is $\mathcal
F_q$-measurable for each rational $q$. $\mathcal T_{t_0}$, $\mathcal B_{t_0}$, $\mathcal T$ and $\mathcal B$ are events
by Step 1 of the proof of Lemma~\ref{A:UI-LemEfminf} and countable unions. Write $f=\outreq\ge0$. \emph{The liminf.}
The liminf of $f(q)/q$ over rationals is at least that over reals. Conversely, for reals $t_n\to\infty$ along which
$f(t_n)/t_n$ tends to the real liminf, a rational $q_n>t_n$ in the interval on which $f=f(t_n)$ has $f(q_n)/q_n\le
f(t_n)/t_n$. So $\{\liminf_tf(t)/t\ge\kappa\}$ is a countable operation on measurable functions. \emph{$\mathcal
L_{t_0}$.} Its right side $g$ increases in $t$, and $\Lambda_\eta(t_0)$ is $\mathcal F_{t_0}$-measurable. If
$f(t)<g(t)$ at a real $t>t_0$, then a rational $q>t$ with $f(q)=f(t)$ has $f(q)<g(t)\le g(q)$; so $\mathcal L_{t_0}$
is the intersection over rationals $q>t_0$ of $\{f(q)\ge g(q)\}$. \emph{$D'_{t_0}$.} $Q(t_0)$ is read from the path
up to $t_0$, $U$ and the turn counts of present sessions; $Y_m$ is $\mathcal F_m$-measurable; $N_1(m,t_0]$ and
$N_2(m,t_0]$ count arrivals up to $t_0$ with their turn counts, revealed at arrival; $\{\sigma_0\le m\}\in\mathcal
F_m$. \emph{$J^\uparrow$, $J^\downarrow$.} They are functions of $\Pi_{t_0}$. A failure of $J^\uparrow$ at some $s$
is strict and $N(u_i,u_i+\cdot\,]$ is right-continuous, so it persists at rationals just above $s$; a failure of
$J^\downarrow$ is strict, the count is non-decreasing and the bound continuous, so it persists at rationals just below
$s$. \emph{$E^{\rm free}_{t_0}$} is an event of the path of $X^F$, a measurable function of the driving data and $U$.
\emph{$\mathcal B^{\rm lin}$:} the path of $X$ up to every integer $m$ is $\mathcal F_m$-measurable, so the whole path
is $\mathcal F_\infty$-measurable.

\paragraph{Constants.}\label{FM:sec-const}
Table~\ref{FM:tab-const} lists the constants, in normalized units, with $\kappa_0=(\rho'-\beta)/\Wmax$. $v'$ and $\pi_k$ are not evaluated; $\pi_k$ is astronomically small and has
no quantitative content.

\paragraph{Not proved.} (1) Clause (ii)(c) conditioned on the backlog event $\{\Lambda(t_0)\ge v_\delta\}\cap
\{\sigma_0<t_0\}$ alone is false in free mode (Proposition~\ref{FM:prop-cx}); only the bound $1/2$ on the smaller
event $D'_{t_0}$ is proved, and a bound $1-\delta$ on any event is not claimed. (2) For $G_2=0$, the claims on
$\outreq$ are outside this extension (see App.~\ref{A:singleturn} for fixed speed). (3) No time scale: nothing bounds $t^*$, the size of a burst that starts the trap, or a
recovery time. (4) The hit claim of (a) says nothing about follow-ups that are never sent or never admitted, and the
theorem says nothing about throughput.

\ifdefined\FloatBarrier\FloatBarrier\fi

%% file: sections/lean/tab_modelengines.tex
On the default configuration the test rates are, in sessions per second, \num{LREF135} ($1.35\,\lref$),
\num{LREF165} ($1.65\,\lref$), \num{LREF080} ($0.80\,\lref$) and \num{LREF115} ($1.15\,\lref$), against the model's
boundary $\mustar\lmiss=\num{LREFSTAR}$ under the identification of Sec.~\ref{sec:mapping}.
\begin{table}[t]
\caption{The model beside the engines: the model's rules. S: our reading of the engines' source; P: a probe, one
request at a time on a small pool (App.~\ref{app:hypotheses}); SAT: the closed-loop saturation runs (SGLang, seed
values \num{SATSEEDS}).}\label{tab:mapping}\label{tab:hypmap}
\centering\scriptsize
\setlength{\tabcolsep}{2pt}\renewcommand{\arraystretch}{1.0}
\begin{tabular}{@{}>{\raggedright\arraybackslash}p{2.15cm} >{\raggedright\arraybackslash}p{4.15cm}
  >{\raggedright\arraybackslash}p{1.6cm}@{}}
\toprule
Model & Engines & Broken?\\
\midrule
FCFS admission & S: the same & no\\
Keep mode & S, P: the same & no\\
Whole-context entries & S: the longest cached prefix is reused; P: eviction cuts a context from its tail & yes;
variant (App.~\ref{app:hypotheses})\\
Eviction only at admission, no refresh & S: eviction at any allocation; SGLang refreshes waiting requests' prefixes
(on in our script) & yes; not covered\\
A running request runs to the end & S: both can stop one; logs: no SGLang retraction in \num{RTSGRUNS} runs, vLLM
\num{RTVLPRE} preemptions in each burst run that lost its hits & yes on vLLM; part (ii) only, at first
admission, keep mode, for a model with vLLM's order of preemption and re-entry, not its memory pressure
(App.~\ref{PE:sec})\\
(H3) and (H4), every instant & SAT, 300k: flat in the mean, $d={}$\num{SATD} \num{SATDCI}; windows: p5 \num{SATWP5},
mean of the windows \num{SATWMEAN}; native pool: unresolved & mean only\\
\bottomrule
\end{tabular}
\end{table}

%% file: floats/fig_certificate.tex
\begin{figure}[t]
  \centering
  \includegraphics[width=\columnwidth]{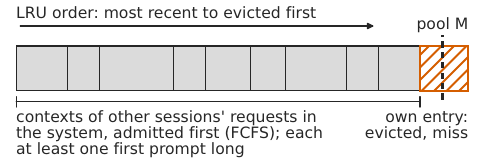}
  \caption{The miss certificate, inequality~\eqref{sec5:eq-miss}, in keep mode. The cache in LRU order when a
  follow-up of session $i$ is admitted (schematic, widths illustrative): the other sessions' requests sent before it and
  still outstanding were admitted before it (FCFS), so their contexts, each at least $x_{\min}$ tokens, are more
  recent than $i$'s own entry, which is evicted first; if they and that entry exceed the pool $\poolM$, the follow-up
  misses, whatever else the cache holds.}\label{fig:certificate}
\end{figure}

%% file: sections/lean/appPreempt.tex
\providecommand{\supp}[1]{\ref*{S-#1}}
\providecommand{\psref}[1]{\ifcsname r@#1\endcsname\ref{#1}\else\ref{#1}\fi}

\subsection{Servers that preempt running requests}\label{PE:sec}

\paragraph{The model with preemption.}\label{PE:model}
\ModelK{} runs every admitted request to its end; vLLM stops running requests when memory runs short and computes
them again: \num{RTVLPRE} preemptions in each of the \num{RTVLLOST} vLLM runs of the burst arm, all of which lost
their hits (post hoc counts of the engine's counter; Table~\ref{tab:mapping}, App.~\ref{RT:sec}). We add that step. Take
\modelK{} of Definition~\ref{A:modelK} in keep mode, and let the server's candidate next event
(item~\ref{A:modelK-con}) also be the \emph{preemption} of a running request $q=(j,k)$, any running request. A
\emph{run} of a request lasts from one of its admissions to its next preemption or to its completion, and the work
rule (C) is read per run: the work $w$ of a run is fixed at its admission, the request is served only while it runs,
and it completes when the service received in its current run reaches $w$. At a preemption $q$ leaves the running
set, its reservation $e_q$ is released, the service of the run is discarded, the server leaves in the pool nothing
or one idle item of session $j$, of a size in $(0,e_q]$ and with a recency that is the preemption or an earlier
event, and $q$ is put back in the queue. The waiting requests form a list, the queue: a request that is sent joins
its end, only its first element, the head, may be admitted (item~\ref{A:modelK-fcfs}; the server need not admit a
head that fits), and a preempted request is inserted at a position that the server chooses. Every admission, the
first or a later one, follows item~\ref{A:modelK-lru}: the session's idle item, if resident, is removed (an admission
\emph{with the item}), and idle items are evicted in increasing recency, those of equal recency in the fixed order
of labels, until (Inv) holds. The order $\prec$ stays the order of the sends; the requests that run in the initial
state are in their first run and count as admitted, in the order $\prec$, and its waiting requests have never been
admitted. Two conditions are asked of every server below.
\emph{\textup{(Run-$\varsigma$)}:} a candidate preemption is legal only if the run has lasted at least $\varsigma$,
for a fixed $\varsigma>0$ (a run of the initial state is measured from time~0), and has received less than its work;
at equal times a completion that is due comes before the server's candidate.
\emph{\textup{(Owe)}:} the first run of a request has the work of (C), $c^h_k$ if a follow-up is admitted with its
item and $c^m_k$ otherwise; the work $w'$ of a later run satisfies
$w-\omega\le w'\le c^m_k$,
where $w$ and $\omega<w$ are the work and the received service of the run that the last preemption stopped (here
$\omega$ is a service received, not a remaining work). So a resumed run owes at least what the stopped run still
owed and at most the miss work; nothing else is asked of it, and it may owe less than $c_{\min}$.
A stronger work rule is assumed where it is named.
\emph{\textup{(Owe$^+$)}, the full work rule:} \textup{(Owe)}, and $w'\ge c_{\min}$ unless the run is admitted with
an item of size at least $\underline y$, for a constant $\underline y\in(0,\infty]$ of the server.
The server may insert a preempted request at any position unless a \emph{position rule} is named.
\emph{\textup{(Ahead)}:} a preempted request is inserted before every waiting request that has never been admitted.
\emph{\textup{(Head)}:} before every waiting request; a case of \textup{(Ahead)}.
\emph{\textup{(Place)}:} at its place in the order $\prec$; a case of \textup{(Ahead)} when in the initial state
every running request precedes in $\prec$ every waiting one, for example when the initial state is empty (proof of
Lemma~\ref{PE:lem-order}\,\ref{PE:lo-ahead}).
\emph{\textup{(Back)}:} after every waiting request.
The candidate, the victim, the position, the item left, the work of a later run and the rates are measurable
functions of $(\mathcal E_n,U)$, resp.\ of $(\mathcal E_n,U,t-t_n)$, defined on every history, where the history also
lists a preemption with its position and the item left, and an admission with its work; the hypotheses on the server
are assumed along the path of $X$ (Path), and as in App.~\ref{A:sub-A2} an illegal candidate, a preemption with a
position or an item left that is not allowed included, is dropped, a work outside the bounds of \textup{(Owe)} (of
\textup{(Owe$^+$)} where it is assumed) is replaced by the nearest bound, and under (Hi) the rates are truncated,
without changing $X$. The rate $\sigmam$ uses the work of the current run. $\mathrm{Hits}$, $\mathcal T_{t_0}$ and
$\mathcal T$ are read for \emph{first} admissions: $\mathcal T_{t_0}$ is the event that no follow-up sent at a time
$>t_0$ is admitted with its item at its first admission. Nothing says when the server preempts, and every statement
below holds for every rule; the model reserves a request's whole memory at its admission, so nothing in it forces a
preemption. This is the model of Definition~\ref{RT:def} (there: retraction), without refresh, with any position
allowed, with the tie rule of \textup{(Run-$\varsigma$)}, with the runs of the initial state admitted in the order
$\prec$, and with its work rule \textup{(W$_{\rm re}$)}, which asks $c_{\min}\le w'$ of every resumed run, replaced by
\textup{(Owe)}, which does not.

\begin{theorem}[The upper side with re-entry ahead of the requests never admitted]\label{PE:thm-up}
Take the model with preemption, in keep mode, with any victim and any item left, \textup{(Run-$\varsigma$)},
\textup{(Owe)} and the position rule \textup{(Ahead)}. Assume \textup{(K$_{\rm fm}$)}, \textup{(R)}, \textup{(Hi)},
\textup{(S$_*$)} and $\lambda>\mustar\lmiss$ ($\rhoK>\mustar$). The pool $\poolM\ge\Emax$ and the hit costs are
arbitrary. Then, almost surely:
\begin{enumerate}[label=(\alph*), ref=(\alph*), leftmargin=*, itemsep=1pt]
\item\label{PE:thm-up-a} $P(\mathcal T)=1$: there is a finite random time $t^*$ such that no follow-up sent after
$t^*$ is admitted with its item at its first admission. Each such follow-up $(j,k)$ has a first run of work $c^m_k$
and receives at least $c^m_k$ of service before it completes; a later admission of it may be with the item its own
stopped run left. For every $\epsilon\in(0,\rhoK-\mustar)$, $\outreq(t)\ge b'_\epsilon$ for every large $t$.
\item\label{PE:thm-up-b} $\displaystyle\liminf_{t\to\infty}\frac{\outreq(t)}t\ \ge\ \frac{\rhoK-\mustar}{\Wmax}$,
and the same lower bound holds for $n(t)/t$ and for the number of sessions with a waiting request divided by $t$.
\item\label{PE:thm-up-c} \emph{The first form of clause \textup{(ii)(c)} of Theorem~\ref{thm:threshold-full}.} Let
$\epsilon_0$, $b'$, $\muinf$, $\rho'$, $t_0>t_B$, $\delta$, $\eta$, $\Lambda(t_0)$, $C_G$, $C_H$, $a_\delta$ and
$v_\delta$ be exactly as there, except that $V(t_0)$ values a waiting request that has been preempted at the work it
owed when it was stopped. Then, almost surely on $\{\Lambda(t_0)\ge v_\delta\}\cap\{\sigma_0<t_0\}$,
\[P\big(\mathcal T_{t_0}\cap\{\outreq(t)\ge b'\ \forall\,t\ge t_0\}\ \big|\ \mathcal F_{t_0}\big)\ \ge\
1-\delta.\]
\end{enumerate}
Nothing is assumed on the number of preemptions or on the work they discard. So clauses (ii)(a), (ii)(b) and the
first form of (ii)(c) of Theorem~\ref{thm:threshold-full} hold for this
model, read for first admissions. Not included: a bound on the time to the trap, the
form of (ii)(c) under (K), and free mode.
\end{theorem}
\begin{proof}
Fix $\epsilon\in(0,\rhoK-\mustar)$. The second half of (S$_*$) is (U$_\infty$) with $b'=b'_\epsilon$ and
$\muinf=\min(\mustar+\epsilon,\muhi)$, and $\rhoK>\muinf$. We prove \ref{PE:thm-up-a} to \ref{PE:thm-up-c} under
(K$_{\rm fm}$), (R), (Hi), (U$_\infty$) and $\rhoK>\muinf$, with $\muinf$ in place of $\mustar$ in
\ref{PE:thm-up-b}; then $\epsilon\downarrow0$ along a sequence. The plan is that of App.~\ref{A:sub-A8}
and~\ref{A:sec-steps}, in theorem units, with one change of method: the forced-miss process of
Definition~\ref{A:UI-DefXF} and the coupling of Lemmas~\ref{A:UI-LemA} and~\ref{A:UI-LemCpp} are not used; an
induction over the events of $X$ does their work (Step~4). We work on paths with finitely many arrivals in bounded
time. Lemma~\ref{PE:lem-order} below gives the pathwise facts; its proof uses neither the rates nor the works.
Three tools of this appendix are needed for the construction with preemption, and
App.~\ref{PE:S-tools} proves them for it: Lemma~\ref{A:LF-Lem6}\,(a), Lemma~\ref{A:FM-LemDfm} and
Lemma~\ref{A:FM-LemO}. Lemma~\ref{A:LL-FactTC} holds as printed (its proof uses the sends and the completions only),
and Lemma~\ref{A:FM-Eq01} concerns $P_Z$ only.

\emph{Step 1 (works).} Let a request $(j,k)$ have the runs $1,\dots,m$, with works $w_1,\dots,w_m$ and received
services $\omega_1,\dots,\omega_m$. By (C), $w_1\in\{c^h_k,c^m_k\}$; by (Owe), $w_l\le c^m_k$ and
$w_{l+1}\ge w_l-\omega_l$. Summing, $w_m-\omega_m\ge w_1-\sum_{l\le m}\omega_l$: the work a request still owes, plus
all the service it has received, is at least $w_1\ge c_{\min}$. A request that completes has received at least $w_1$
in all, hence at least $c^m_k$ if its first admission was without its item.

\emph{Step 2 (completions in a window; the bound of Lemma~\ref{A:UI-LemC}, with another proof).} For
$0\le a\le a'$, at most $R_{\max}+\muhi(a'-a)/c_{\min}$ requests complete at times in $[a,a']$; so at most that many
tool calls $c\notin\mathcal C_0$ have $L_c\in[a,a']$. Let $\Sigma_a$ be the event state after the last event before
the time $a$ (the initial state if $a=0$). A request that completes in $[a,a']$ either has been admitted and is not
completed in $\Sigma_a$, and there are at most $R_{\max}$ such requests (Lemma~\ref{PE:lem-order}\,\ref{PE:lo-ahead});
or it is admitted for the first time at a time $\ge a$, and then it receives all its service, at least $c_{\min}$ by
Step~1, during $[a,a']$, in which at most $\muhi(a'-a)$ is delivered, by (Hi).

\emph{Step 3 (the valuation).} Fix a deterministic $t_0\ge t_B$, and let $n_0$ be the index of the last event at a
time $\le t_0$. For $n\ge n_0$ value each session present in the state after the $n$-th event, at the time $t_n$
(the state after the $n_0$-th event is valued at the time $t_0$), at the sum of $c^m_l$ over its turns not yet
sent, plus the value of its outstanding request $(j,k)$, if it has one: the work it still owes in its current run,
if it runs; $c^h_k$, if it waits, has never been admitted and was sent at a time $\le t_0$; $c^m_k$, if it waits,
has never been admitted and was sent at a time $>t_0$; and $w-\omega$, if it waits after a preemption that stopped a
run of work $w$ and received service $\omega$. Let $V_n$ be the total; $V_{n_0}=V(t_0)$. A \emph{late hit} is the
first admission, with its item, of a follow-up sent at a time $>t_0$; $H_n$
is the number of late hits among the events $n_0+1,\dots,n$; $A^m(t_0,t)$ is the sum of $\sum_{k\le T_j}c^m_k$ over
the sessions that arrive in $(t_0,t)$; and $\Delta=\max_{2\le k\le K}(c^m_k-c^h_k)$ ($\Delta=0$ if $K=1$). Then for
every $n>n_0$
\begin{equation}\label{PE:val}
V_n\ \ge\ V(t_0)+A^m(t_0,t_n)-\int_{t_0}^{t_n}\sigma(u)\,du-\Delta H_n;
\end{equation}
for every $n\ge n_0$ the state after the $n$-th event has at least $V_n/\Wmax$ present sessions; and in every event
state all present sessions but at most $R_{\max}$ are worth at least $c_{\min}$. Indeed, between events the owed
works decrease at the total rate $\sigma$. At the events after $n_0$: an arrival adds a session of value
$\sum_{k\le T_j}c^m_k$; a send
moves $c^m_k$ from ``not sent'' to ``waiting, sent after $t_0$''; a first admission replaces $c^h_k$ by $c^h_k$ or
$c^m_k$, or replaces $c^m_k$ by $c^m_k$, except at a late hit, where it replaces $c^m_k$ by $c^h_k\ge c^m_k-\Delta$;
a preemption replaces the owed work $w-\omega$ by the value $w-\omega$; a later admission replaces $w-\omega$ by
$w'\ge w-\omega$, by (Owe); a completion removes an owed work~0; an eviction changes nothing. So only a late hit
lowers the value, by at most $\Delta$, and every arrival in $(t_0,t_n)$ is among the events $n_0+1,\dots,n$. A
present session is worth at most $\Wmax$, because an owed work is at most $c^m_k$ (Step~1). A present session whose
request neither runs nor waits after a preemption is in a tool call or has a request that was never admitted, and is
worth at least $c_{\min}$; the others number at most $R_{\max}$ (Lemma~\ref{PE:lem-order}\,\ref{PE:lo-ahead}). The
same inequality holds for $X(t)$, $t>t_0$, with $A^m(t_0,t]$, $\int_{t_0}^t\sigma$ and the late hits at times
$\le t$.

\emph{Step 4 (a deep backlog persists; in place of Lemmas~\ref{A:UI-LemA}, \ref{A:UI-LemCpp}
and~\ref{A:UI-LemEfminf}).} Let $\rho'\in(\muinf,\rhoK)$, $\delta\in(0,1)$ and $t_0>t_B$ be given, with $\eta$,
$\Lambda(t_0)$, $C_G$, $C_H$, $a=a_\delta$ and $v_\delta$ as in clause (ii)(c), and put
$b''=\max(b',\poolM/x_{\min})$. Let $\mathcal B^\circ_{t_0}$ be the event that $\sigma_0<t_0$ and that, for every
$n\ge n_0$, the state after the $n$-th event has at least $b''$ outstanding requests.
\emph{(4a) No late hit.} Suppose that $\sigma_0<t_0$ and that the states after the events $n_0,\dots,n-1$ have at
least $b''$ outstanding requests. Let $r=(i,k+1)$ be a late hit among the events $n_0+1,\dots,n$, sent at $S>t_0$.
Its previous turn completes at an event of the process, since the other follow-ups are sent at times
$\le\sigma_0<t_0$. Its send has an index in $(n_0,n)$, so the state $S^-$ is the state after an event of index in
$[n_0,n)$ and has at least $b''$ outstanding requests, all of other sessions (session $i$ is in its tool call):
$|\mathrm{Out}(S^-)|\ge b''\ge\poolM/x_{\min}$. By Lemma~\ref{PE:lem-order}\,\ref{PE:lo-cert}, $r$ is admitted
without its item: a contradiction. So $H_n=0$; and
$\mathcal B^\circ_{t_0}\subseteq\mathcal T_{t_0}\cap\{\outreq(t)\ge b'\text{ for every }t\ge t_0\}$, because every
$X(t)$, $t\ge t_0$, is the state after an event of index $\ge n_0$.

\emph{(4b) Three events.} Let $G_{t_0}$ and $H_{t_0}$ be the events $G$ and $H$ of clause (ii)(c) for the arrivals
after $t_0$, that is for $\Pi_{t_0}$ (no burst arrives after $t_0>t_B$). By Lemma~\ref{PE:S-lem-cond}\,(a),
$\Pi_{t_0}$ is independent of $\mathcal F_{t_0}$ and has the law of $\Pi$; so
$P(G_{t_0}^c\mid\mathcal F_{t_0})+P(H_{t_0}^c\mid\mathcal F_{t_0})\le2\delta/3$. Give the sessions present in
$X(t_0)$ the positions $1,\dots,n(t_0)$ in a fixed order of labels, and the $l$-th Poisson arrival after $t_0$ the
position $n(t_0)+l$; the label $\mu(p)$ at position $p$ is $\mathcal F_{t_0}$-measurable. Let $\Omega_a$ be the
event that $Z_{\mu(p),k}<\eta p+a$ for all $p\ge1$ and $k\le K$ with $L_{\mu(p),k}>t_0$.
By part (b) of Lemma~\ref{PE:S-lem-cond}, with $B=[\eta p+a,\infty)$, a decomposition over the values of
$\mu(p)$, a union bound and Lemma~\ref{A:FM-Eq01},
$P(\Omega_a^c\mid\mathcal F_{t_0})\le K\sum_{p\ge1}\bar G_\ge(\eta p+a)\le(K/\eta)E[(Z-a)^+]\le\delta/3$.

\emph{(4c) The induction.} On $\{\Lambda(t_0)\ge v_\delta\}\cap\{\sigma_0<t_0\}\cap G_{t_0}\cap H_{t_0}\cap\Omega_a$
we show by induction on $n\ge n_0$ that the state after the $n$-th event has at least $b''$ outstanding requests.
For $n=n_0$: $\outreq(t_0)=n(t_0)-n_{\rm tool}(t_0)\ge V(t_0)/\Wmax-n_{\rm tool}(t_0)\ge\Lambda(t_0)\ge v_\delta\ge
b''$. Let $n>n_0$, the claim being true for $n_0\le m<n$; put $t=t_n$ and $s=t-t_0$. For $u\in[t_0,t)$ the state
that governs $u$ is the state after an event of index in $[n_0,n)$; it has at least $b''\ge b'$ outstanding
requests, so $\sigma(u)\le\muinf$ by (U$_\infty$). By (4a), $H_n=0$. On $G_{t_0}$,
$A^m(t_0,t)\ge\rho's-C_G$ (a limit from the left). By~\eqref{PE:val} the state has at least
$(V(t_0)-C_G+(\rho'-\muinf)s)/\Wmax$ present sessions. A session in a tool call in the state is in the tool call it
was in at $t_0$, or in a tool call $c=(\mu(p),k)$ with $L_c\in(t_0,t]$ and $p\le N_t:=n(t_0)+N_{\rm arr}(t_0,t]$;
the end of that tool call is not among the first $n$ events, so $L_c+Z_c\ge t$, and on $\Omega_a$,
$Z_c<h:=\eta N_t+a$, so $L_c\in[t-h,t]$. By Step~2 there are at most $R_{\max}+\muhi h/c_{\min}$ such tool calls,
and on $H_{t_0}$,
$h\le\eta n(t_0)+\eta(2\lambda s+C_H)+a$. Together, the state has at least
\begin{multline*}
\Lambda(t_0)-\frac{C_G}{\Wmax}-R_{\max}-\frac{\muhi(\eta C_H+a)}{c_{\min}}\\
+s\Big(\frac{\rho'-\muinf}{\Wmax}-\frac{2\lambda\muhi\eta}{c_{\min}}\Big)\ \ge\ b''
\end{multline*}
outstanding requests: the coefficient of $s$ is non-negative by the choice of $\eta$, and
$v_\delta=b''+C_G/\Wmax+R_{\max}+\muhi(\eta C_H+a)/c_{\min}$. Hence, almost surely on
$\{\Lambda(t_0)\ge v_\delta\}\cap\{\sigma_0<t_0\}$, $P(\mathcal B^\circ_{t_0}\mid\mathcal F_{t_0})\ge1-\delta$. With
(4a) this is \ref{PE:thm-up-c}, for $\epsilon=\epsilon_0$.

\emph{Step 5 (the trap: Steps U1 to U3 of the proof of Proposition~\ref{A:UI-St2}, with three changes).} Read those
steps in theorem units (the service delivered in a window of length~1 is at most $\muhi$, and $\eta/c_{\min}$
becomes $\muhi\eta/c_{\min}$), with $\eta$, $\Lambda$ and $v=v_{1/2}$ of Step~4, $b_C=R_{\max}+\muhi/c_{\min}$,
$C_1=(\muhi+c_{\min}(R_{\max}+b_C))/\Wmax+b_C$ and the valuation of Step~3.
(1) In U1, for an arrival of the window whose turn~1 runs, or waits after a preemption, at $m+1$: its value is at
least the work it owes, which with the service it has received is at least $c^m_1$ (Step~1); this stands for ``owed
plus received equals $c^m_1$''. A turn~1 that has completed has received at least $c^m_1$ (Step~1); this stands for
``received $c^m_1$''.
(2) In U1, for the sessions present at $m$: at most $b_C$ of them leave in the window, and
$n_{\rm tool}(m+1)\le n_{\rm tool}(m)+b_C$, by Step~2 in place of Lemma~\ref{A:UI-LemC}; and at most $R_{\max}$ of
them have at $m+1$ a request that runs or waits after a preemption
(Lemma~\ref{PE:lem-order}\,\ref{PE:lo-ahead}), in place of ``at most $R_{\max}$ requests run''; every other one is
worth at least $c_{\min}$ (Step~3). So U1 ends with the same inequality,
$\Lambda(m+1)\ge N c^m_1/(2\Wmax)-n_{\rm tool}(m)-C_1$.
(3) Lemma~\ref{PE:S-lem-cond}\,(a) stands for Lemma~\ref{A:LF-Lem6}\,(a) in U1,
Lemma~\ref{PE:S-lem-tool}\,(a) for Lemma~\ref{A:FM-LemDfm} in U2, and in U3 Step~4 stands for
Lemma~\ref{A:UI-LemEfminf}: on $A''_m$,
$P(\mathcal B^\circ_{m+1}\mid\mathcal F_{m+1})\ge1/2$.
With these changes U3 gives $P(\bigcup_m\mathcal B^\circ_m)=1$, and by (4a) $P(\mathcal T)=1$ and
$\outreq(t)\ge b'$ for every large $t$. A follow-up first admitted without its item has a first run of work $c^m_k$
and receives at least $c^m_k$ (Step~1). This is \ref{PE:thm-up-a}.

\emph{Step 6 (the growth: the proof of Corollary~\ref{A:UI-St3}, with two changes).} In its part (3) the valuation
is that of Step~3, and its claim, on $\mathcal B^\circ_{t_0}$ and for every $t\ge t_0$, is~\eqref{PE:val} for
$X(t)$, with no late hit and $\sigma\le\muinf$ on $[t_0,t)$. In its part (2), Lemma~\ref{PE:S-lem-tool}\,(b)
stands for Lemma~\ref{A:FM-LemO}. Parts (1) and (4) are as printed, with $\bigcup_m\mathcal B^\circ_m$ for
$\mathcal B$; at most $R_{\max}$ requests run (Lemma~\ref{PE:lem-order}\,\ref{PE:lo-fin}). This gives
\ref{PE:thm-up-b} with
$\muinf$ in place of $\mustar$.
\end{proof}

\begin{lemma}[First admissions follow the sends; the certificate at the first admission]\label{PE:lem-order}
In the model with preemption, with any position rule unless one is named, on every path with finitely many arrivals
in bounded time (no hypothesis on the rates is used, and none on the works of the later runs):
\begin{enumerate}[label=(\roman*), ref=(\roman*), leftmargin=*, itemsep=1pt]
\item\label{PE:lo-fin} \emph{Local finiteness and the pool.} Finitely many events occur in bounded time. (Inv)
holds in every event state; a session holds at most one idle item, and none while its request runs; at most
$R_{\max}$ requests run. Between the completion of a turn $(j,k)$ at an event of the process and the first admission
of $(j,k+1)$, the only idle item that session $j$ can hold is the item of $(j,k)$.
\item\label{PE:lo-first} \emph{First admissions follow the sends.} The waiting requests that have never been
admitted stand in the queue in the order $\prec$. When a request is admitted for the first time, every request sent
before it has been admitted.
\item\label{PE:lo-ahead} \emph{Under \textup{(Ahead)}}: in every event state, every waiting request that has been
admitted stands before every waiting request that has not. So at the first admission of a request $r$, \emph{every
request sent before $r$ runs or has completed}; and in every event state at most $R_{\max}$ requests have been
admitted and are not completed.
\item\label{PE:lo-cert} \emph{The certificate at the first admission.} Let $r=(i,k+1)$ be a follow-up in the scope
of App.~\ref{A:sub-A3}, sent at $S$ and admitted for the first time at $A$, with own size $s_i$, and suppose that it
is admitted with its item at $A$. Let $\mathcal W$ be the set of the $q\in\mathrm{Out}(S^-)$ that wait just before
$A$ (not the $\mathcal W$ of Proposition~\ref{RT:prop1}). Then
\[\textstyle\sum_{q\in\mathrm{Out}(S^-)\setminus\mathcal W}x_q+s_i\le\poolM,\]
and every $q\in\mathcal W$ was preempted between $S$ and $A$ and inserted behind $r$. Under \textup{(Ahead)},
$\mathcal W=\emptyset$. Hence, under \textup{(Ahead)}, a follow-up sent while
$\sum_{q\in\mathrm{Out}(S^-)}x_q+s_i>\poolM$, in particular while at least $\poolM/x_{\min}$ requests of other
sessions are outstanding, is admitted without its item at its first admission, and its first run has work
$c^m_{k+1}$: Lemma~\ref{A:ST-A2b} holds for first admissions.
\item\label{PE:lo-wait} \emph{For every position rule.} If $r$ is as in \ref{PE:lo-cert} and
$n=|\mathrm{Out}(S^-)|$, then at least $n-(\poolM-s_i)/x_{\min}$ preemptions occur between $S$ and $A$, and
\[A-S\ \ge\ \varsigma\Big(\frac{n-(\poolM-s_i)/x_{\min}}{R_{\max}}-1\Big).\]
\end{enumerate}
\end{lemma}
\begin{proof}
\ref{PE:lo-fin} Arrivals at times $\le t$: at most $B+N(t)$. Every other event at a time $\le t$ concerns one of
the $R(t)$ requests of Lemma~\ref{A:LL-FactLF}. The runs of one request are disjoint intervals, and a run that ends
with a preemption has length at least $\varsigma$; so a request has at most $t/\varsigma$ preemptions and
$1+t/\varsigma$ admissions at times $\le t$, one send and at most one completion. An eviction removes an item that
was in the initial state, was inserted at a completion or was left at a preemption, and an item leaves the pool at
most once. So, with $I_0$ the number of idle items of the initial state, at most $B+N(t)+I_0+(4+3t/\varsigma)R(t)$
events other than event~0 occur at times $\le t$. The
statements on the pool hold in the initial state (item~\ref{A:modelK-init}) and are kept by every event: at an
admission the session's idle item, if it holds one, is removed, the evictions restore (Inv), which is possible
because $\sum_{\rm running}e+e_{\rm head}\le\poolM$, and no item of the session enters while its request runs (an
item of session $j$ enters only at a completion or a preemption of a request of $j$); at a completion of $q$, $e_q$
leaves and $x_q\le e_q$ enters (H2); at a preemption of $q$, $e_q$ leaves and at most an item of size $\le e_q$
enters. (Inv) and (H1) bound the running requests by $R_{\max}$. For the last statement: just before the completion
of $(j,k)$ session $j$ holds no idle item, the completion inserts the item, and until the first admission of
$(j,k+1)$ no request of $j$ runs.

\ref{PE:lo-first} By induction over the events. In the initial state the waiting requests stand in the order
$\prec$ and have never been admitted (item~\ref{A:modelK-init}). A send appends a request that follows in $\prec$
every request sent before; a preemption inserts a request that has been admitted and does not change the order of
the others; an admission removes the head. Let $r$ be admitted for the first time and $q\prec r$. If $q$ had never
been admitted, it would wait and stand before $r$; but $r$ is the head.

\ref{PE:lo-ahead} By induction: in the initial state no waiting request has been admitted; a send appends at the
end a request never admitted; an admission removes the head; a preemption inserts an admitted request before every
request never admitted, by (Ahead). (\emph{\textup{(Place)} is a case of \textup{(Ahead)} when in the initial
state every running request precedes in $\prec$ every waiting one}: a preempted request that was admitted at an
event of the process precedes in $\prec$ every request never admitted, by \ref{PE:lo-first}; one that runs in the
initial state precedes the waiting requests of the initial state by that condition, and every later send by
item~\ref{A:modelK-init}. Without that condition \textup{(Place)} can put a preempted request behind a waiting
request of the initial state that was sent before it.) Just before its first admission $r$
is the head and has never been admitted, so no admitted request waits; a request $q\prec r$ has been admitted by
\ref{PE:lo-first}, does not wait, and so runs or has completed. Let $\mathcal A$ be the set of the requests that
have been admitted and are not completed. Its members run in the initial state. It grows only at a first admission;
just before one, none of its members waits, so after it all its members run, and there are at most $R_{\max}$ of
them by \ref{PE:lo-fin}.

\ref{PE:lo-cert} Let $L$ be the completion of $(i,k)$. Between $L$ and $A$ session $i$ has no running request, so by
\ref{PE:lo-fin} its only idle item is the item inserted at $L$, of size $s_i$ and recency $L$, and before $A$ it
leaves the pool only by an eviction; being resident just before $A$, it is resident in every event state between
$L$ and $A$. Let $q\in\mathrm{Out}(S^-)\setminus\mathcal W$, of session $j\ne i$. It was sent before $S$ and is not
completed before $S$; by \ref{PE:lo-first} it has been admitted before $A$. Just before $A$ it does not wait: it
runs, and holds $e_q\ge x_q$, or it has completed at an event $C$ after $S$, hence after $L$. In the second case its
item, of size $x_q$ and recency $C$, is still resident just before $A$. It was not evicted: an eviction takes the
idle items in increasing recency, and the item of $i$, of the smaller recency $L$, is not evicted before $A$. It
was not removed at an admission of $j$: after $C$ the only request of $j$ is its next turn, sent after $S$; it
follows $r$ in $\prec$ and by \ref{PE:lo-first} is not admitted before $r$. So just before $A$ the pool holds, for
every $q\in\mathrm{Out}(S^-)\setminus\mathcal W$, an object of the session of $q$ of size at least $x_q$, and the
item of $i$; these sessions are distinct, and (Inv) gives the inequality. This is part (b) of the proof of
Lemma~\ref{A:ST-A1}, in which ``every $q\prec r$ is admitted before $A$'' now comes from \ref{PE:lo-first} and holds
for first admissions only.
Let $q\in\mathcal W$. It has been admitted before $A$ and waits just before $A$, so it has been preempted; let $v$
be its last preemption before $A$. If $v$ were before $S$, $q$ would wait at $S$ and $r$ would join the queue behind
it; two requests that both wait keep their relative order, so $q$ would be admitted before $r$. So $v$ is after
$S$, and for the same reason $q$ was inserted at $v$ behind $r$. Under (Ahead) a request preempted between $S$ and
$A$ is inserted before $r$, which waits and has never been admitted; so $\mathcal W=\emptyset$. If
$|\mathrm{Out}(S^-)|\ge\poolM/x_{\min}$, then $\sum_{\mathrm{Out}(S^-)}x_q\ge\poolM$ and $s_i>0$. A first admission
without the item has work $c^m_{k+1}$, by (C).

\ref{PE:lo-wait} By \ref{PE:lo-cert}, $x_{\min}(n-|\mathcal W|)+s_i\le\poolM$, and the last preemptions of the
members of $\mathcal W$ are distinct events at times $v\in[S,A]$; so $m=n-(\poolM-s_i)/x_{\min}$ preemptions at
least occur there. Each ends a run that is in progress on $[v-\varsigma,v]\subseteq[S-\varsigma,A]$, by
(Run-$\varsigma$), and at most $R_{\max}$ runs are in progress at an instant. Integrating the number of these runs
in progress over $[S-\varsigma,A]$ gives $\varsigma m\le R_{\max}(A-S+\varsigma)$.
\end{proof}

\begin{corollary}[A model with vLLM's order]\label{PE:cor-vllm}
Take the model with preemption in keep mode and assume \textup{(K$_{\rm fm}$)}, \textup{(R)}, \textup{(Hi)} and
\textup{(S$_*$)}, as in Theorem~\ref{PE:thm-up}.
A model with vLLM's order of preemption and re-entry (the request admitted last is preempted and goes to the front
of the queue; what it leaves stays cached until evicted; a resumed request owes at least what its stopped run had
not computed; a preempted run has lasted at least one scheduler step) is of this kind, so above $\mustar\lmiss$ the
hits at first admission stop for good and the queue grows linearly in that model, for any number of preemptions. The
model reserves a request's whole memory at admission, so nothing in it forces a preemption: it covers the order and
the recomputation, not the memory pressure that makes the engine preempt.
\end{corollary}
\begin{proof}
The rule is \textup{(Head)}, with the request admitted last as victim, an item left at the preemption,
\textup{(Run-$\varsigma$)} with $\varsigma$ one scheduler step, and \textup{(Owe)}; apply Theorem~\ref{PE:thm-up}.
The reading of the engine is that of App.~\ref{RT:sec}; no hit of a resumed request at a later scheduling is
covered.
\end{proof}

\paragraph{The lower side.}
Clause (i) of Theorem~\ref{thm:threshold-full} bounds the rate of the service that is delivered. With preemption part of
that service is discarded, and the hypotheses say nothing about how much.

\begin{example}[Clause (i) fails as printed]\label{PE:ex-low}
Take any instance of \modelK{}, from the empty state. The server admits the head as soon as it fits, gives the whole
rate~1 to the running request that was admitted last, and preempts that request at the instant at which the service
received in its run reaches half the work of the run; nothing is left, the request returns to the head, and every
later run has the miss work. These are vLLM's victim and position rules, with nothing left; \textup{(Owe)} holds,
and \textup{(Run-$\varsigma$)} holds with $\varsigma=c_{\min}/2$. The total rate is~1 whenever a request runs, so
the server meets (I), (Hi), (Sat$^m$-1) and (S$_*$), with $\mustar=\muone=\muhi=1$. \emph{It completes nothing}: a
run receives service only while it is the run admitted last, and it is stopped when it has received half its work.
So for every $\lambda>0$ no session leaves, and clause (i) fails for every $\lambda<\mustar\lmiss$.
\end{example}

\begin{theorem}[The lower side when the work spent is bounded]\label{PE:thm-low}
Take the model with preemption, with any position rule, any victim and any item left, \textup{(Run-$\varsigma$)}
and \textup{(Owe)}. Assume \textup{(K$_{\rm fm}$)}, \textup{(R)} with rates that are locally integrable on every
history, \textup{(I)}, \textup{(S$_*$)}, and
\begin{description}[leftmargin=0pt, itemsep=1pt, font=\normalfont]
\item[\textup{(Spend)}] \emph{the server spends at most $\Theta$ times the all-miss work}: there are $\Theta\ge1$
and $C_L\ge0$ such that on every path, for all $0\le a\le a'$,
\[\int_a^{a'}\sigmam(u)\,du\ \le\ \Theta\big(\tilde V^m(a)+A^m(a,a']\big)+C_L,\]
where $\tilde V^m(a)$ is the sum of $c^m_k$ over the turns, not completed in $X(a)$, of the sessions present in
$X(a)$, and $A^m(a,a']$ the sum of $\sum_{k\le T_j}c^m_k$ over the sessions that arrive in $(a,a']$.
\end{description}
\textup{(Spend)} holds with $\Theta=1+\kappa$ and $C_L=0$ if no request is preempted more than $\kappa$ times, and
with $\Theta=1$ if there is no preemption. Let $\lambda<\mustar\lmiss/\Theta$, and for
$\epsilon\in(0,\mustar-\Theta\rhoK)$ put
\[\psi=1-\frac{\Theta\rhoK}{\mustar-\epsilon},\qquad
\hat N=b_\epsilon-2+\max\Big(1,\Big\lceil\frac{2\lambda D}{\psi}\Big\rceil\Big).\]
Then, almost surely:
\begin{enumerate}[label=(\alph*), ref=(\alph*), leftmargin=*, itemsep=1pt]
\item\label{PE:thm-low-a} $\displaystyle\limsup_{t\to\infty}\frac1t\big|\{u\le t:\outreq(u)\ge b_\epsilon\}\big|\le
\frac{\Theta\rhoK}{\mustar-\epsilon}$;
\item\label{PE:thm-low-b} $\displaystyle\liminf_{t\to\infty}\frac1t\big|\{u\le t:n(u)\le\hat N\}\big|\ge
\frac\psi2$;
\item\label{PE:thm-low-c} if moreover \textup{(K)} and \textup{(Sat$^m$-1)} hold:
$\displaystyle\liminf_{t\to\infty}\frac1t\big|\{u\le t:n(u)=0\}\big|\ge c_\Theta>0$, with the constant $c_\Theta$
of App.~\ref{PE:S-empty}; so the system is empty at arbitrarily large times and no busy period is infinite.
\end{enumerate}
\ref{PE:thm-low-a} and \ref{PE:thm-low-b} hold for every tool-time law of finite mean; for $\Theta=1$ they are
clauses (i)(a) and (i)(b) of Theorem~\ref{thm:threshold-full}, with the same constants. \emph{The factor
$1+\kappa$ cannot be improved}: for every integer $\kappa\ge1$, every instance with all sizes~1, $\poolM=1$ and
$c^h_k=c^m_k$ for every $k$, from the empty initial state, and every $\lambda>\lmiss/(1+\kappa)$, there is a server
with unit rate and at most $\kappa$
preemptions per request that meets (I), (Hi), (Sat$^m$-1) and (S$_*$) with $\mustar=1$, and for which
$\liminf_t\outreq(t)/t>0$ almost surely.
\end{theorem}
\begin{proof}
We work on locally finite paths (Lemma~\ref{PE:lem-order}\,\ref{PE:lo-fin}).
\emph{A request runs whenever one is outstanding.} Let $\outreq(u)\ge1$. If no request ran in $X(u)$, some request
would wait there, and by (I) the head would be admitted at the time $u$; but $X(u)$ is the state after all events at
the time $u$. So if $\outreq(u)\ge b_\epsilon$ then $\sigmam(u)\ge\mustar-\epsilon$, by (S$_*$).

\emph{Useful runs.} Call a run \emph{lost} if it ends with a preemption and \emph{useful} otherwise. The
miss-valued service of a run of $(j,k)$, of work $w$, that has received $\omega$ is $\omega c^m_k/w\le c^m_k$. A run
in progress at an instant of $(a,a']$ belongs to a request that is not completed in $X(a)$, of a session present in
$X(a)$ or arriving in $(a,a']$, and a request has at most one useful run, its last. So the miss-valued service that
useful runs receive in $(a,a']$ is at most $\tilde V^m(a)+A^m(a,a']$; and a request with at most $\kappa$
preemptions has at most $1+\kappa$ runs, which gives \textup{(Spend)} with $\Theta=1+\kappa$.

\ref{PE:thm-low-a} $(\mustar-\epsilon)\,|\{u\le t:\outreq(u)\ge b_\epsilon\}|\le\int_0^t\sigmam\le
\Theta(\tilde V^m(0)+A^m(0,t])+C_L$, and $A^m(0,t]/t\to\rhoK$ almost surely, by the strong law.

\ref{PE:thm-low-b} By Lemma~\ref{A:LL-FactTC}, $\int_0^tn_{\rm tool}(u)\,du$ is at most the total length of the tool
calls of the sessions arrived by $t$: a finite random constant, for the initial and burst sessions, plus
$\sum_{l\le N(t)}\zeta_l$ with $\zeta_l=\sum_{k<T_l}Z_{l,k}$. The $\zeta_l$ are i.i.d.\ with mean $D$ and independent
of the epochs (P5), so $\limsup_t\frac1t\int_0^tn_{\rm tool}\le\lambda D$. Let
$k=\max(1,\lceil2\lambda D/\psi\rceil)-1$. By Markov's inequality on $[0,t]$,
$|\{u\le t:n_{\rm tool}(u)\ge k+1\}|\le\frac1{k+1}\int_0^tn_{\rm tool}$, whose $\limsup$ divided by $t$ is at most
$\lambda D/(k+1)\le\psi/2$. With \ref{PE:thm-low-a}, the set
$\{u\le t:\outreq(u)\le b_\epsilon-1,\ n_{\rm tool}(u)\le k\}$ has measure at least $t(\psi-\psi/2-o(1))$, and on it
$n(u)\le b_\epsilon-1+k=\hat N$.

\ref{PE:thm-low-c} is proved in App.~\ref{PE:S-empty}, by the conditional law of the residual tool times at
integer times.

\emph{Sharpness.} The server preempts each of the first $\kappa$ runs of every request when the run has received
$1-\epsilon_1$ times its work, leaves nothing and returns the request to the head, with the miss work; then every
session needs $(1+(1-\epsilon_1)\kappa)$ times its all-miss work, and $\epsilon_1$ is taken small. The proof is in
App.~\ref{PE:S-servers}\,(S1).
\end{proof}

\begin{proposition}[The boundary]\label{PE:prop-edge}
No pool size, no hit costs and no preemption rule of the class make the queue stable above $\mustar\lmiss$. Below
it preemption can destabilize the system. A server that does not preempt while at least $b_p$ requests are
outstanding keeps, at every rate below $\mustar\lmiss$, its queue below a constant a positive fraction of the time;
it need not empty. In full:
\begin{enumerate}[label=(\alph*), ref=(\alph*), leftmargin=*, itemsep=1pt]
\item\label{PE:edge-a} \emph{Above.} Under the hypotheses of Theorem~\ref{PE:thm-up}, and for the other position
rules under those of Proposition~\ref{PE:prop-back}\,\ref{PE:back-b}: for every $\lambda>\mustar\lmiss$, almost
surely $\liminf_t\outreq(t)/t\ge(\rhoK-\mustar)/\Wmax$. The bound contains neither the pool, nor the hit costs, nor
$\varsigma$, nor the rule. The class of the first sentence is this one: \textup{(Run-$\varsigma$)} with
\textup{(Ahead)} and \textup{(Owe)}, or with any position rule and \textup{(Owe$^+$)}; for \textup{(Back)} with
\textup{(Owe)} alone the bound is open (item (i) of ``What is not proved'' at the end of this sub-section).
\item\label{PE:edge-b} \emph{Below.} The server of Example~\ref{PE:ex-low} completes nothing at every rate, and the
servers of the last statement of Theorem~\ref{PE:thm-low} make the queue grow linearly at every rate above
$\mustar\lmiss/(1+\kappa)$, with $\kappa$ preemptions per request; all meet the hypotheses of clause (i).
\item\label{PE:edge-c} \emph{No preemption while the backlog is deep.} In the model with preemption, with any
position rule, any victim and any item left, \textup{(Run-$\varsigma$)} and \textup{(Owe)}, assume
\textup{(K$_{\rm fm}$)}, \textup{(R)} with rates that are locally integrable on every history, \textup{(I)},
\textup{(S$_*$)}, and
\textup{(Deep)}: there is an integer $b_p\ge1$ such that no preemption occurs in an event state with at least $b_p$
outstanding requests. Let $\lambda<\mustar\lmiss$, $\epsilon\in(0,\mustar-\rhoK)$,
$\varphi_\epsilon=\frac12\big(1-\rhoK/(\mustar-\epsilon)\big)$ (as in Theorem~\ref{thm:threshold-full}\,(i)),
$c^m_{\max}=\max_kc^m_k$, $r_p=\min(R_{\max},b_p-1)$ and
\[\hat b=\max\Big(b_\epsilon,\ b_p+\Big\lceil\frac{r_p\,c^m_{\max}\,\lambda E[T]}{(\mustar-\epsilon)\,\varphi_\epsilon}
\Big\rceil\Big).\]
Then, almost surely, $\limsup_t\frac1t|\{u\le t:\outreq(u)\ge\hat b\}|\le1-\varphi_\epsilon$ and
$\liminf_t\frac1t|\{u\le t:n(u)\le\hat b-2+\max(1,\lceil2\lambda D/\varphi_\epsilon\rceil)\}|\ge\varphi_\epsilon/2$.
The threshold is $\hat b$, not $b_\epsilon$. Since $r_p\le b_p-1$, both statements hold with $b_p-1$ in place of
$r_p$, and that threshold contains neither the pool nor the hit costs.
\item\label{PE:edge-d} \emph{It need not empty.} For every $b_p\ge2$ and every instance with the empty initial
state there is a server with \textup{(Deep)} that meets (I), (Hi), (Sat$^m$-1) and (S$_*$) and under which, at every
rate, the system is never empty after the first arrival. So \ref{PE:edge-c} is not clause (i), which gives a
positive fraction of empty time.
\end{enumerate}
\end{proposition}
\begin{proof}
\ref{PE:edge-a} is Theorem~\ref{PE:thm-up}\,\ref{PE:thm-up-b} and
Proposition~\ref{PE:prop-back}\,\ref{PE:back-b}; \ref{PE:edge-b} is proved where it is stated.

\ref{PE:edge-c} As in the proof of Theorem~\ref{PE:thm-low}, $\sigmam(u)\ge\mustar-\epsilon$ whenever
$\outreq(u)\ge b_\epsilon$. The number of outstanding requests changes by $+1$ at an arrival and at a send, by $-1$
at a completion, and at no other event. Define event indices $\alpha_1<\beta_1<\alpha_2<\dots$: $\alpha_i$ is the
first event after $\beta_{i-1}$ (from event~0 on, for $i=1$) after which the state has at least $\hat b$ outstanding
requests, and $\beta_i$ the first event after $\alpha_i$ after which it has at most $b_p-1$ ($\beta_i=\infty$ if
there is none). The events $\alpha_i,\dots,\beta_i-1$ are the $i$-th \emph{crossing}. Every state with at least
$\hat b$ outstanding requests is the state after an event of a crossing. The state after each event of a crossing
has at least $b_p$ outstanding requests, so by \textup{(Deep)} no preemption has an index in $(\alpha_i,\beta_i]$.
If $\beta_i<\infty$, at least $\hat b-b_p+1$ completions have an index in $(\alpha_i,\beta_i]$; so, with $C(t)$ the
number of completions at times $\le t$, at most $1+C(t)/(\hat b-b_p+1)$ crossings begin at times $\le t$.
Now let a lost run receive service at a time $u\le t$ with $\outreq(u)\ge\hat b$, in the $i$-th crossing. Its
preemption comes later, hence after the event $\beta_i$ ($\beta_i<\infty$: no preemption follows $\alpha_i$ in a
crossing that does not end): the run is in progress in the state just before $\beta_i$.
That state follows an event of the crossing and has at least $b_p$ outstanding requests, the state after $\beta_i$
has at most $b_p-1$, and one event changes the number by at most~1; so that state has exactly $b_p$ outstanding
requests and $\beta_i$ is a completion. The run that completes at $\beta_i$ is useful, and at most
$\min(R_{\max},b_p)$ requests run in that state. So at most $\min(R_{\max},b_p)-1\le r_p$ lost runs are in progress
there, each with miss-valued service at most $c^m_{\max}$. With the bound on the useful runs of the proof of
Theorem~\ref{PE:thm-low},
\begin{multline*}
(\mustar-\epsilon)\,\big|\{u\le t:\outreq(u)\ge\hat b\}\big|\ \le\ \tilde V^m(0)+A^m(0,t]\\
+r_p\,c^m_{\max}\Big(1+\frac{C(t)}{\hat b-b_p+1}\Big).
\end{multline*}
$C(t)$ is at most the number of requests of the sessions arrived by $t$, so $\limsup_tC(t)/t\le\lambda E[T]$.
Dividing by $t$, the $\limsup$ of $|\{u\le t:\outreq(u)\ge\hat b\}|/t$ is at most
$\rhoK/(\mustar-\epsilon)+r_pc^m_{\max}\lambda E[T]/((\mustar-\epsilon)(\hat b-b_p+1))
\le(1-2\varphi_\epsilon)+\varphi_\epsilon$. The second statement follows as \ref{PE:thm-low-b} of
Theorem~\ref{PE:thm-low}, with $\hat b$ for $b_\epsilon$ and $\varphi_\epsilon$ for $\psi$.

\ref{PE:edge-d} The server applies the rule of Example~\ref{PE:ex-low} in the states with fewer than $b_p$
outstanding requests, preempting at once a run that has received more than half its work; in the others it does not
preempt and gives the whole rate to one running request, chosen at each event and kept until the next event. Then
no request completes from a state with fewer than $b_p$ outstanding requests, so a completion leaves at least
$b_p-1\ge1$ of them (App.~\ref{PE:S-servers}\,(S2)).
\end{proof}

\begin{proposition}[Re-entry at the back]\label{PE:prop-back}
In the model with preemption:
\begin{enumerate}[label=(\alph*), ref=(\alph*), leftmargin=*, itemsep=1pt]
\item\label{PE:back-a} \emph{With nothing left, no count of outstanding requests guarantees a miss}, already for a
pool that holds two contexts and a server that runs one request at a time. Take any instance with all sizes~1,
$\poolM\ge2$, $G_2>0$ and an empty initial state, and $\varsigma\in(0,c_{\min})$. There is a server with the
position rule \textup{(Back)} that leaves nothing at a preemption, runs at most one request at a time, and meets
\textup{(Run-$\varsigma$)}, \textup{(Owe)} (and \textup{(Owe$^+$)}, with $\underline y=\infty$), (I), (R), (Hi)
and (S$_*$) with $\mustar=1$, such that every follow-up is admitted with its item at its first admission, whatever
the number of requests outstanding at its send. So for
every $\lambda>0$, almost surely, infinitely many follow-ups hit at their first admission, and $P(\mathcal T)=0$. The
server obeys both leave rules (E) and (S) of Definition~\ref{RT:def}.
\item\label{PE:back-b} \emph{Under every position rule the hits at first admission number $O(\log t)$.} Take the
model with preemption with any position rule, any victim and any item left, \textup{(Run-$\varsigma$)}, and the full
work rule \textup{(Owe$^+$)}, with its constant $\underline y\in(0,\infty]$. Assume \textup{(K$_{\rm fm}$)},
\textup{(R)}, \textup{(Hi)}, \textup{(S$_*$)} and $\lambda>\mustar\lmiss$. Then, almost surely,
$\liminf_t\outreq(t)/t\ge(\rhoK-\mustar)/\Wmax$, also for $n(t)/t$ and for the sessions with a waiting request,
and, with $\varrho=\varsigma(\rhoK-\mustar)/(R_{\max}\Wmax)$,
\[\limsup_{t\to\infty}\frac{\mathrm{Hits}(t)}{\log t}\ \le\ \frac{\poolM/x_{\min}}{\log(1+\varrho)}.\]
\end{enumerate}
\ref{PE:back-b} bounds a count, not a fraction: in \ref{PE:back-a} every admitted follow-up hits. Its constant has
no content at engine scale, where $\varsigma$ is one scheduler step. The rule of \ref{PE:back-a} is not SGLang's,
which leaves the prompt cached; for that rule Proposition~\ref{RT:prop1}\,(c) states a certificate with a larger
count.
\end{proposition}
\begin{proof}
\ref{PE:back-a} The server serves the only running request at rate~1 and admits the head at once when no request
runs. When a non-final turn $(i,k)$ completes, it \emph{protects} session $i$ until the follow-up $(i,k+1)$ is
admitted: every other request that is admitted meanwhile is preempted when its run has lasted $\varsigma$, leaves
nothing, re-enters at the back and has the miss work again. No turn completes meanwhile, so the item of $i$ stays
the most recent idle item, and an admission with no request running never evicts the most recent idle item of a
pool with $\poolM\ge2$; after finitely many runs the follow-up is the head and is admitted with its item.
App.~\ref{PE:S-servers}\,(S3) gives the proof, and the variant $\poolM=3$, reservations of size~2, items of
size~1 for a server that admits the head as soon as it fits. With $\poolM=2$,
Lemma~\ref{PE:lem-order}\,\ref{PE:lo-cert} gives a miss under \textup{(Ahead)} as soon as two requests of other
sessions are outstanding at the send.

\ref{PE:back-b} is proved in App.~\ref{PE:S-back}, by Steps 1 to 6 of the proof of
Theorem~\ref{PE:thm-up} with the changes listed there. Among them: $R_{\max}+\lfloor\poolM/\underline y\rfloor$
stands for $R_{\max}$, with a valuation raised to $c_{\min}$ for a preempted waiting request whose session holds no
item of size $\underline y$; and in Step~4 the wait of Lemma~\ref{PE:lem-order}\,\ref{PE:lo-wait} bounds the late
hits, at a deeper level $b''$, in place of (4a). The same wait gives the bound on $\mathrm{Hits}(t)/\log t$ once
the queue grows linearly.
\end{proof}

\paragraph{What is not proved.}\label{PE:open}
(i)~Whether Proposition~\ref{PE:prop-back}\,\ref{PE:back-b} holds with \textup{(Owe)} in place of
\textup{(Owe$^+$)} is open under re-entry at the back: there the bound on the completions in a window fails
(App.~\ref{PE:S-bank}).
(ii)~Whether the order $\log t$ in that proposition is attained.
(iii)~The boundary of a given rule between $\mustar\lmiss/\Theta$ and $\mustar\lmiss$.
(iv)~Theorem~\ref{PE:thm-low}\,\ref{PE:thm-low-c} for a general tool-time law; clause (i)(d) with
preemption; the form of clause (ii)(c) under (K); the time to the trap; free mode.
(v)~Allocations that grow in whole blocks at decode steps, with evictions there; partial matches, refresh or swap; and whether the
engines keep an admission watermark.
(vi)~SGLang's rule (re-entry at the back, the prompt left) under \textup{(Owe)}: the certificate of
Proposition~\ref{RT:prop1}\,(c) and the lower side of Proposition~\ref{RT:prop3}\,(b) were not derived again
without the floor $c_{\min}\le w'$ of Definition~\ref{RT:def}.
(vii)~The reading of the two engines is that of App.~\ref{RT:sec}; where vLLM's counter of cached tokens is
read for a request that was preempted and resumed was not examined.
(viii)~\textup{(Place)} for an arbitrary initial state: Theorem~\ref{PE:thm-up} is then proved under
\textup{(Owe$^+$)} only (App.~\ref{PE:S-place}).

%% file: sections/lean/appA_lower.tex
\subsection{Lower side I: work, Little's inequality and the bounded-population clause}\label{A:sub-A5}

Sub-sections~\ref{A:sub-A5} and~\ref{A:sub-A6} prove the lower side of the threshold. The result they build is
Theorem~\ref{A:LF-Thm1} below: clauses (a) to (e) of the lower side for every tool-time law with finite mean, for one
level $b$ of outstanding requests and two rate constants $\mu_1\le\mu_b$. This sub-section proves its clauses (a) and (b), and the lemma
on good instants that the rest of the proof uses. Sub-section~\ref{A:sub-A6} proves clauses (c) to (e).
Sub-section~\ref{A:sub-A7} derives from it Theorem~1$'$\,(i) and clauses (i)(a) to (e) of
Theorem~\ref{thm:threshold}. Every quantity is in the original units of the costs; no rate is normalized.

\emph{How the lower side is proved.} Clause (a) is a balance of the work at miss cost: while at least $b$ requests are
outstanding, miss-valued work is served at rate at least $\mu_b$, and the miss-valued work that arrives grows like
$\rhoK t$ (Theorem~\ref{A:LL-Thm1}). Clause (b) adds Little's inequality: the time average of the number of sessions in
tool calls is at most $\lambda D$ (Theorem~\ref{A:LL-Thm2}). For (c) and (d), the instants with at most $N_g$ sessions
present and no tool call older than $A_g$ in progress have lower density at least $\varphi$
(Lemma~\ref{A:LF-Lem5}); from such an instant the system empties within time $s_g$ with conditional probability at
least $\delta_E$ (Lemma~\ref{A:LF-Lem10}), and from an empty state a follow-up hits with a conditional probability
bounded below (Lemma~\ref{A:LF-Lem11}). Lemmas~\ref{A:LF-Lem6} and~\ref{A:LF-Lem7} give these bounds at stopping
times, and the martingale strong law (Lemma~\ref{A:TS-LemM}) turns them into the long-run bounds $\cemp$ and $\chit$.
Clause (e) follows from (a) to (d) for each fixed initial state.

\paragraph{Hypotheses used here.}
(K$_{\rm fm}$), (K), (C), (I), (R$_{\rm loc}$), (Sat$^m$-1) and (Hi) are those of App.~\ref{A:sub-A1}. In this
sub-section and the next, (Sat$^m$-b) is read for a given integer $b\ge1$ and a given constant $\mu_b>0$: $\sigmam(t)\ge
\mu_b$ at every $t$ at which some request runs and $\outreq(t)\ge b$.
This reading drops the condition $\mu_b\ge\mu_1$ of App.~\ref{A:sub-A1}; where both bounds are needed, that condition
is part of (Sat$^m$) below. We write \textbf{(Sat$^m$)} for (Sat$^m$-1) and
(Sat$^m$-b) together, with $b\ge1$ and $0<\mu_1\le\mu_b$; \textbf{($\rho$)} for $\lambda<\mu_b\lmiss$, that is
$\rhoK<\mu_b$; and \textbf{(G$_2$)} for $G_2=P(T\ge2)>0$. Two other hypotheses on the tool times are used for the
first two theorems.
\begin{itemize}
\item \textbf{(K$_{\rm any}$)}, any tool times: (K$_{\rm fm}$) with its tool-time clause (item~\ref{A:modelK-tool}) replaced by: the $Z_c$, $c\in\mathcal C$, are
  $[0,\infty)$-valued random variables, with no condition on their law, and the tool-time family is removed from (P5) (no
  independence of the tool times from anything is assumed). It is used for Theorem~\ref{A:LL-Thm1} only.
\item \textbf{(TT-L)}, fresh data i.i.d.: the fresh turn counts $(T_l)_{l\ge1}$ are i.i.d.; the fresh tool times $(Z_{l,k})_{l\ge1,\,k\le
  K}$ are i.i.d.\ with mean $\bar z<\infty$; these two families are independent; every other tool time (of the burst and
  initial sessions, initial residuals included) is finite almost surely. (K$_{\rm fm}$) implies (TT-L), and so does (K)
  (proof of Theorem~\ref{A:LL-Thm2}, last paragraph).
\end{itemize}

\paragraph{Notation.}
$X(u)$ is the state after all events at times $\le u$, and ``at $u$'' means in $X(u)$; $n(u)$, $n_{\rm tool}(u)$ and
$\outreq(u)=n(u)-n_{\rm tool}(u)$ count the present sessions, those in a tool call, and those with a request outstanding.
$\mathcal C$ is the set of tool-call indices, $\mathcal C_0$ the finite set of tool calls in progress at time~0, and
$L_c$, $\Gamma_c$ the start and the end of $c$, with $\Gamma_c-L_c=Z_c$ (App.~\ref{A:sub-A4}, Lemma~\ref{A:LL-FactTC}).
$n(0)$ is the number of sessions of the initial state; bursts at time~0 are among the $B$ burst sessions. Each bound
below that uses $n(0)$ also holds if $n(0)$ is read in $X(0)$, since $n(0)+B$ covers the bursts at time~0 in either
reading. $N(t)$ is the number of Poisson epochs in $(0,t]$, and fresh sessions carry the labels $1,2,\dots$ in arrival
order. $\tilde V^m(a)$ is the miss-valued remaining work of the sessions present at $a$: a running request $q$ with owed
work $\omega_q(a)$ is valued at $c^m_{k(q)}\omega_q(a)/w_q$, and every waiting or unsent turn $k$ at $c^m_k$.
$A^m(a,a']$ is the miss-valued work $\sum_{k\le T_j}c^m_k$ of the sessions arriving in $(a,a']$. $I_0$ is the number
of idle items at time~0. We put $D=E[T-1]\,\bar z$, the mean total tool time of a session; $\lambda D$ is the mean
number of sessions in tool calls that Little's law gives when every session completes. For integers $b\ge1$ and $N\ge0$,
$L_N(t)=|\{u\in[0,t]:\outreq(u)<b,\ n(u)>N\}|$. $\mathrm{Hits}(t)$ is the number of follow-ups admitted in $[0,t]$
that hit; $\mathrm{Fol}_s(t)$ the number of follow-ups sent by $t$, a follow-up waiting or running in the initial state
counted as sent; $\mathrm{Fol}_a(t)$ the number of follow-ups admitted in $[0,t]$.

For the lemmas on emptying we also need: $\sigma_0=\max\{\Gamma_c:c\in\mathcal C_0\}$ ($\sigma_0=0$ if $\mathcal C_0=
\emptyset$), the end of the last tool call in progress at time~0, a stopping time that is finite almost surely;
$t_*=\max(t_B,\sigma_0)$; $\bar G_>(y)=P(Z>y)$ for $y\ge0$, which is non-increasing, right-continuous and tends to 0;
$r_A=\min\{r\ge A:\bar G_>(r)\le\frac12\bar G_>(A)\}$ for $A\ge0$ (the minimum exists by Lemma~\ref{A:LF-Lem8}); and,
for an integer $N\ge0$ and a real $A\ge0$, the set of \emph{good instants}
\begin{equation}\label{A:LF-eqGood}
\begin{aligned}
\mathrm{Good}_{N,A}=\big\{u\ge t_*:{}&n(u)\le N,\text{ and }u-L_c\le A\text{ for}\\
&\text{every tool call $c$ in progress at }u\big\}.
\end{aligned}
\end{equation}
For $u\ge t_*\ge\sigma_0$ every initial tool call has ended ($\Gamma_c\le\sigma_0\le u$), so the tool calls in progress
at $u$ are not in $\mathcal C_0$ and their ages $u-L_c$ are defined.

The constants $\varphi$, $N_g$, $A_g$, $r_g$, $s_g$, $s'_g$, $\delta_E$, $\delta_H$, $\cemp$ and $\chit$ are those
of~\eqref{A:LF-const} at $(b,\mu_1,\mu_b)$, and $m_L$, $N_L$ are its $m_b$, $N_b$.

\begin{theorem}[The lower side for every tool-time law with finite mean\twin{A:LF-Thm1}]\label{A:LF-Thm1}
\qstatus{LOWERFM}{(}{.) }Assume (K$_{\rm fm}$), (I), (C), (R$_{\rm loc}$), (Sat$^m$) and ($\rho$). Then, from the given
initial state, for every server obeying (I), (R$_{\rm loc}$) and (Sat$^m$), almost surely:
\begin{itemize}
\item[(a)] $\displaystyle\limsup_{t\to\infty}\frac1t\big|\{u\le t:\outreq(u)\ge b\}\big|\le\frac{\rhoK}{\mu_b}$;
\item[(b)] $\displaystyle\liminf_{t\to\infty}\frac1t\big|\{u\le t:n(u)\le N_L\}\big|\ge\varphi$;
\item[(c)] $\displaystyle\liminf_{t\to\infty}\frac1t\big|\{u\le t:n(u)=0\}\big|\ge\cemp>0$; in particular the system is
  empty at arbitrarily large times, no busy period is infinite, and the set of instants at which no request is
  outstanding is unbounded and has infinite measure;
\item[(d)] if (G$_2$) holds: $\displaystyle\liminf_{t\to\infty}\frac{\mathrm{Hits}(t)}t\ge\chit>0$, and
  $\displaystyle\liminf_t\frac{\mathrm{Hits}(t)}{\mathrm{Fol}_a(t)}\ge\liminf_t\frac{\mathrm{Hits}(t)}{\mathrm{Fol}_s(t)}
  \ge\frac{\chit}{\lambda E[T-1]}>0$; in particular, infinitely many follow-ups hit;
\item[(e)] the same holds when the initial state (with the burst sizes and turn counts, and the initial residuals) is
  random, almost surely finite, and independent of the other driving data (as a random element of a standard Borel
  space; the burst times stay deterministic).
\end{itemize}
The constants depend only on $b$, $\mu_1$, $\mu_b$, $\lambda$, $K$, the law of $T$, the miss costs and the tool-time law
$P_Z$. $N_L$ and $N_g$ depend on $P_Z$ only through $\bar z$; $A_g$ and $r_g$ depend on its tail. The constants do not
depend on $\poolM$, the hit costs, any upper rate bound, the sizes, the retention mode, the bursts or the initial state
(initial residuals included).
They are explicit and positive, but have no quantitative content at engine scale.
\end{theorem}

Clauses (a) and (b) are Theorem~\ref{A:LL-Thm1}(b) and Theorem~\ref{A:LL-Thm3}(b) below (Lemma~\ref{A:LF-Lem5}).
Clauses (c) to (e) are proved in App.~\ref{A:sub-A6}.

\paragraph{Work, and the time with at least $b$ requests outstanding.}

\begin{theorem}[Clause (a) for any tool times\twin{A:LL-Thm1}]\label{A:LL-Thm1}
\qstatus{LITTLE}{(}{.) }Assume (K$_{\rm any}$), (I), (C), (R$_{\rm loc}$), and (Sat$^m$-b) for an integer $b\ge1$ and a
constant $\mu_b>0$.
\begin{itemize}
\item[(a)] On every locally finite path, for every $t\ge0$,
  \begin{equation}\label{A:LL-eqThm1a}
  \begin{gathered}
  \mu_b\,\big|\{u\in[0,t]:\outreq(u)\ge b\}\big|\le\tilde V^m(0)+A^m(0,t],\\
  \tilde V^m(0)\le(n(0)+B)\Wmax<\infty .
  \end{gathered}
  \end{equation}
\item[(b)] Almost surely, $\displaystyle\limsup_{t\to\infty}\frac1t\big|\{u\in[0,t]:\outreq(u)\ge b\}\big|\le
  \frac{\rhoK}{\mu_b}$.
\end{itemize}
No condition on $\lambda>0$ is used; (b) says nothing when $\rhoK\ge\mu_b$. In particular clause (a) of
Theorem~\ref{A:LF-Thm1} holds under (K$_{\rm any}$), hence under (K$_{\rm fm}$), with (I), (C), (R$_{\rm loc}$) and
(Sat$^m$).
\end{theorem}

\begin{proof}
Fix a locally finite path (probability one, by Lemma~\ref{A:LL-FactLF}) and $t\ge0$. The map $u\mapsto X(u)$ is
right-continuous and piecewise constant with finitely many jumps on $[0,t]$, so the sets below are finite unions of
intervals.

\emph{Step 1 (split).} Write $\{u\in[0,t]:\outreq(u)\ge b\}=A_1\cup A_2$, where $A_1$ is the part where some request
runs and $A_2$ the part where none runs.

\emph{Step 2 ($A_2$ has measure 0).} At $u\in A_2$, $\outreq(u)\ge b\ge1$ and no request runs, so some request waits
and none runs. There is no such instant: with none running the reservations are 0, every idle item can be
evicted, and the head has $e\le\Emax\le\poolM$ by (H1), so the head fits (FCFS admission, App.~\ref{A:sub-A1}); by (I)
it is admitted at the time of the last event at or before $u$, so in $X(u)$ it runs. So $A_2$ is empty and $|A_2|=0$. This step
uses (I), (H1), the admission rule and local finiteness. No tool time enters.

\emph{Step 3 (the miss-valued accounting).} Let $q$ be a request that runs at some instant of $[0,t]$. It belongs to a
session present at 0 or arriving in $(0,t]$. By (C), $q$ receives service only while it runs, at the rate $\sigma_q$
that the rule fixes, and it completes when its received service reaches $w_q$. Its miss-valued service in $[0,t]$ is
$\frac{c^m_{k(q)}}{w_q}\int_{[0,t]}\sigma_q(u)\mathbf 1\{q\text{ runs at }u\}\,du$.
\begin{itemize}
\item If $q$ runs in $X(0)$ with owed work $\omega_q(0)$, this is at most $c^m_{k(q)}\omega_q(0)/w_q$, which is $q$'s
  term in $\tilde V^m(0)$.
\item Otherwise $q$ is admitted at a time in $(0,t]$, and this is at most $c^m_{k(q)}$. Then $q$ is a waiting or unsent
  turn of a session present in $X(0)$, counted at $c^m_{k(q)}$ in $\tilde V^m(0)$, or a turn of a session arriving in
  $(0,t]$, counted at $c^m_{k(q)}$ in $A^m(0,t]$.
\end{itemize}
Distinct requests are distinct terms, and finitely many requests run in $[0,t]$ (Lemma~\ref{A:LL-FactLF}). Summing,
\begin{equation}\label{A:LL-eq31}
\int_0^t\sigmam(u)\,du\ \le\ \tilde V^m(0)+A^m(0,t].
\end{equation}
Each session present in $X(0)$ contributes at most $\sum_{k\le T_j}c^m_k\le\Wmax$ to $\tilde V^m(0)$: its current turn
at most $c^m_k$ (a running request owes at most its work, so $c^m_k\omega/w\le c^m_k$), and each later turn $c^m_k$. At
most $n(0)+B$ sessions are present in $X(0)$, so $\tilde V^m(0)\le(n(0)+B)\Wmax<\infty$. The integrals exist because
the rates are measurable and locally integrable on every history (R$_{\rm loc}$), which also makes the construction well
defined. This step uses (C), (R$_{\rm loc}$) and the finite initial state. No tool time enters: the tool times decide
when turns are sent, not how much work they carry. The same accounting on an interval $[a,a']$, $0\le a\le a'$, gives
\begin{equation}\label{A:LL-eqWorkInt}
\int_a^{a'}\sigmam(u)\,du\ \le\ \tilde V^m(a)+A^m(a,a'],
\end{equation}
and each session present at $a$ contributes at most $\Wmax$ to $\tilde V^m(a)$: over its whole run a request receives
miss-valued service $c^m_k$, and after $a$ at most $c^m_k\omega_q(a)/w_q$.

\emph{Step 4 ($A_1$).} By (Sat$^m$-b), $\sigmam(u)\ge\mu_b$ at every $u\in A_1$. Since $\sigmam\ge0$,
$\mu_b|A_1|\le\int_{A_1}\sigmam\le\int_0^t\sigmam\le\tilde V^m(0)+A^m(0,t]$ by \eqref{A:LL-eq31}. With Step 2 this
proves (a).

\emph{Step 5 (the strong law).} $A^m(0,t]=B_m(t)+\sum_{l\le N(t)}W_l$, where $B_m(t)\le B\Wmax$ is the miss-valued
work of the burst sessions arriving in $(0,t]$ and $W_l=\sum_{k\le T_l}c^m_k$. The $W_l$ are i.i.d.\ (the $T_l$ are),
with mean $\sum_kG_kc^m_k=1/\lmiss$. Let $\Omega_W$ be the event on which Lemma~\ref{A:LL-FactLF} holds,
$N(t)/t\to\lambda$, and $\frac1n\sum_{l\le n}W_l\to1/\lmiss$. Then $P(\Omega_W)=1$, by the strong law for the Poisson
process and for $(W_l)$. On $\Omega_W$, $N(t)\to\infty$ and $\frac1t\sum_{l\le N(t)}W_l=\frac{N(t)}t\cdot\frac1{N(t)}
\sum_{l\le N(t)}W_l\to\lambda/\lmiss=\rhoK$, so $A^m(0,t]/t\to\rhoK$. Dividing (a) by $\mu_bt$ gives (b) on
$\Omega_W$. This step uses the Poisson epochs, the i.i.d.\ turn counts and $B<\infty$. No tool time enters.
\end{proof}

\paragraph{Little's inequality for the sessions in tool calls.}

\begin{theorem}[Little's inequality for the sessions in tool calls\twin{A:LL-Thm2}]\label{A:LL-Thm2}
\qstatus{LITTLE}{(}{.) }Assume:
\begin{itemize}
\item the arrival part of (K$_{\rm fm}$): Poisson($\lambda$) fresh arrivals labelled in arrival order, $B<\infty$ burst sessions at
  deterministic times, a finite initial state, and turn counts bounded by $K$, the fresh ones i.i.d.;
\item the tool-call mechanism of \modelK{}: if $k<T_j$, turn $k+1$ of $j$ is sent $Z_{j,k}$ after turn $k$ completes, and
  an initial session in a tool call sends at its residual;
\item (TT-L).
\end{itemize}
Let $X$ be built by the candidate-event construction (App.~\ref{A:sub-A2}) with any server whose rates obey
(R$_{\rm loc}$). No rate bound, no (I) and no hit rule are used. There is an event $\Omega_L$ of probability one on which:
\begin{itemize}
\item[(a)] for every $t\ge0$, $\displaystyle\int_0^tn_{\rm tool}(u)\,du\ \le\ S_0+\sum_{l=1}^{N(t)}Y_l$, where
  $Y_l=\sum_{k=1}^{T_l-1}Z_{l,k}$, and $S_0<\infty$, defined in \eqref{A:LL-eq33}, is the sum over the initial and burst
  sessions $j$ of their tool times $Z_{j,k}$, $1\le k\le T_j-1$, with the initial residuals included;
\item[(b)] $\displaystyle\limsup_{t\to\infty}\frac1t\int_0^tn_{\rm tool}(u)\,du\ \le\ \lambda D$;
\item[(c)] for every real $m>0$, $\displaystyle\limsup_{t\to\infty}\frac1t\big|\{u\in[0,t]:n_{\rm tool}(u)\ge m\}\big|
  \ \le\ \frac{\lambda D}m$;
\item[(d)] for all integers $b\ge1$ and $N\ge b-1$, with $m=N+2-b\ge1$, $\displaystyle\limsup_{t\to\infty}
  \frac{L_N(t)}t\le\frac{\lambda D}m$.
\end{itemize}
(K$_{\rm fm}$) and (K) imply (TT-L). When $T=1$ almost surely, $\lambda D=0$.
\end{theorem}

\begin{proof}
Fix a path on which Lemma~\ref{A:LL-FactLF} holds, and $t\ge0$.

\emph{Step 1 (pathwise).} By Lemma~\ref{A:LL-FactTC}, for $u\in[0,t]$, $n_{\rm tool}(u)=\sum_c\mathbf 1\{L_c\le
u<\Gamma_c\}$. On $[0,t]$ only the finitely many $c$ with $L_c\le t$ contribute, so we may integrate term by term:
\begin{equation}\label{A:LL-eq32}
\begin{aligned}
\int_0^tn_{\rm tool}(u)\,du&=\sum_{c:\,L_c\le t}\big|[L_c,\Gamma_c)\cap[0,t]\big|\\
&\le\sum_{c:\,L_c\le t}(\Gamma_c-L_c)=\sum_{c:\,L_c\le t}Z_c .
\end{aligned}
\end{equation}
The last equality is Lemma~\ref{A:LL-FactTC} ($\Gamma_c-L_c=Z_c$).

\emph{Step 2 (which tool calls start by $t$).} Let $L_c\le t$. If $c\in\mathcal C_0$, it is an initial tool call.
Otherwise $c=(j,k)$, $k<T_j$, and turn $k$ of $j$ completes at the time $L_c\le t$. Then $j$ is present at $L_c$, so $j$
is an initial session, a burst session, or a fresh session that arrived by $t$. A fresh session that arrived by $t$ has
a label $l\le N(t)$ (labels in arrival order), and then $c=(l,k)$ with $1\le k\le T_l-1$. So every $c$ with $L_c\le t$
lies in
\[
\begin{aligned}
\mathcal C_t:=\mathcal C_0&\cup\{(j,k):j\text{ initial or burst},\ 1\le k\le T_j-1\}\\
&\cup\{(l,k):1\le l\le N(t),\ 1\le k\le T_l-1\}.
\end{aligned}
\]
Every $Z_c$ is $\ge0$, so \eqref{A:LL-eq32} gives
\begin{equation}\label{A:LL-eq33}
\begin{gathered}
\int_0^tn_{\rm tool}(u)\,du\ \le\ S_0+\sum_{l=1}^{N(t)}Y_l,\\
S_0:=\sum_{c\in\mathcal C_0}Z_c+\sum_{j\text{ initial or burst}}\ \sum_{\substack{1\le k\le T_j-1\\(j,k)\notin\mathcal
C_0}}Z_{j,k}.
\end{gathered}
\end{equation}
$S_0$ does not depend on $t$. It is a sum of at most $(n(0)+B)K$ terms, each finite almost surely by (TT-L); so
$S_0<\infty$ almost surely. (Some of these tool calls never start; counting them only enlarges the bound.) This is (a).

\emph{Step 3 (the strong law).} For fresh labels $l\ge1$ the vectors $(T_l,Z_{l,1},\dots,Z_{l,K})$ are i.i.d.: the
$T_l$ are i.i.d., the $Z_{l,k}$ are i.i.d., and the two families are independent (TT-L). So the
$Y_l=\sum_{k=1}^K\mathbf 1\{k<T_l\}Z_{l,k}$ are i.i.d.\ and non-negative. By the independence of $T_l$ and $Z_{l,k}$,
\[
\begin{aligned}
E[Y_l]&=\sum_{k=1}^KP(T>k)\,E[Z]=\bar z\sum_{k\ge1}P(T\ge k+1)\\
&=\bar z\,(E[T]-1)=D\le(K-1)\bar z<\infty .
\end{aligned}
\]
Let $\Omega_L$ be the event on which Lemma~\ref{A:LL-FactLF} holds, $S_0<\infty$, $N(t)/t\to\lambda$, and
$\frac1n\sum_{l\le n}Y_l\to D$. Then $P(\Omega_L)=1$, by the strong law for the Poisson process and for $(Y_l)$. On
$\Omega_L$, $N(t)\to\infty$ and $\frac1t\sum_{l\le N(t)}Y_l=\frac{N(t)}t\cdot\frac1{N(t)}\sum_{l\le N(t)}Y_l\to\lambda
D$. With \eqref{A:LL-eq33} and $S_0/t\to0$ this gives (b). No independence between the epochs and the $Y_l$ is used: the
two limits are combined on one path.

\emph{Step 4 (Markov's inequality on the path).} For every real $m>0$ and every $u$, $m\,\mathbf 1\{n_{\rm tool}(u)\ge
m\}\le n_{\rm tool}(u)$. Integrating over $[0,t]$, $m\,|\{u\in[0,t]:n_{\rm tool}(u)\ge m\}|\le\int_0^tn_{\rm tool}$.
Divide by $mt$ and use (b). This is (c), on $\Omega_L$, for all $m>0$ at once.

\emph{Step 5 (the set $L_N$).} Let $b\ge1$ and $N\ge b-1$ be integers and $m=N+2-b\ge1$. If $\outreq(u)<b$ and
$n(u)>N$, then $\outreq(u)\le b-1$ and $n(u)\ge N+1$, so $n_{\rm tool}(u)=n(u)-\outreq(u)\ge N+2-b=m$. Hence
$L_N(t)\le|\{u\in[0,t]:n_{\rm tool}(u)\ge m\}|$, and (c) gives (d).

\emph{The hypotheses.} (K$_{\rm fm}$) gives (TT-L): item~\ref{A:modelK-turns} of (K$_{\rm fm}$) makes the fresh turn
counts i.i.d.; the tool-time clause of
(K$_{\rm fm}$) makes the fresh tool times i.i.d.\ with law $P_Z$ and mean $\bar z$, the other non-initial tool times of
law $P_Z$ and hence finite almost surely, and the initial residuals finite almost surely; (P5) makes the turn-count family
independent of the tool-time family. (K) is the case $P_Z=\mathrm{Exp}(\bar z)$.
\end{proof}

No property of the server is used beyond (R$_{\rm loc}$), which makes the construction defined: no rate bound, no (I),
no admission rule beyond the model's, no hit rule. The bound is a property of the arrivals and the tool calls alone. The
only facts about the process are Lemmas~\ref{A:LL-FactLF} and~\ref{A:LL-FactTC}; no stopping time and no property of the
exponential law is used.

\paragraph{The bounded-population clause.}

\begin{theorem}[Clause (b) for every tool-time law with finite mean\twin{A:LL-Thm3}]\label{A:LL-Thm3}
\qstatus{LITTLE}{(}{.) }Assume (K$_{\rm fm}$), (I), (C), (R$_{\rm loc}$), and (Sat$^m$-b) for an integer $b\ge1$ and a
constant $\mu_b>0$. Put $D=E[T-1]\bar z$.
\begin{itemize}
\item[(a)] Almost surely, for every integer $m\ge1$,
  \[
  \begin{aligned}
  &\liminf_{t\to\infty}\frac1t\big|\{u\in[0,t]:n(u)\le b+m-2\}\big|\\
  &\qquad\ge\ 1-\frac{\rhoK}{\mu_b}-\frac{\lambda D}m .
  \end{aligned}
  \]
\item[(b)] If $\lambda<\mu_b\lmiss$, let $m_L$ and $N_L=b-2+m_L$ be as in the constants above. Then $N_L$ is an integer,
  $N_L\ge b-1\ge0$, and almost surely
  \[
  \liminf_{t\to\infty}\frac1t\big|\{u\le t:n(u)\le N_L\}\big|\ge\varphi=\tfrac12\Big(1-\frac{\rhoK}{\mu_b}\Big).
  \]
\item[(c)] $N_L$ depends only on $b$, $\mu_b$, $\lambda$, $E[T]$, $\bar z$ and $\rhoK$: so on the law of $T$ and the miss
  costs only through $E[T]$ and $\rhoK$, and on the tool-time law only through its mean. It depends neither on
  $\poolM$, nor on the hit costs, $\mu_1$, $\muhi$, the sizes, the retention mode, the bursts or the initial state. Under
  (K), with $N_*=b-2+\lceil2\lambda(1+4E[T])\bar z/(1-\rhoK/\mu_b)\rceil$, $N_L\le N_*$.
\end{itemize}
In particular clause (b) of Theorem~\ref{A:LF-Thm1} holds. Part (a) holds for every $\lambda>0$ and says nothing when its
right side is $\le0$. (Sat$^m$-1) is not used.
\end{theorem}

\begin{proof}
\emph{(a).} (K$_{\rm fm}$) implies (K$_{\rm any}$) and (TT-L), so Theorems~\ref{A:LL-Thm1} and~\ref{A:LL-Thm2} apply,
and $P(\Omega_W\cap\Omega_L)=1$. Fix a path in $\Omega_W\cap\Omega_L$, $t\ge0$ and an integer $m\ge1$. Since
$n=\outreq+n_{\rm tool}$, at every $u\in[0,t]$ with $n(u)>b+m-2$ we have $\outreq(u)\ge b$ or $n_{\rm tool}(u)\ge m$;
otherwise $n(u)\le(b-1)+(m-1)$. So
\[
\begin{aligned}
&\big|\{u\le t:n(u)\le b+m-2\}\big|\\
&\quad\ge t-\big|\{u\le t:\outreq(u)\ge b\}\big|\\
&\qquad-\big|\{u\le t:n_{\rm tool}(u)\ge m\}\big| .
\end{aligned}
\]
Divide by $t$ and take the $\liminf$. By Theorem~\ref{A:LL-Thm1}(b) and Theorem~\ref{A:LL-Thm2}(c), the $\liminf$ is at
least $1-\rhoK/\mu_b-\lambda D/m$.

\emph{(b).} Now $\rhoK<\mu_b$, so $1-\rhoK/\mu_b>0$ and $m_L$ is a well-defined integer $\ge1$; $N_L=b-2+m_L\ge b-1\ge
0$. If $\lambda D>0$: $m_L\ge2\lambda D/(1-\rhoK/\mu_b)$, so $\lambda D/m_L\le(1-\rhoK/\mu_b)/2$. If $\lambda D=0$:
$\lambda D/m_L=0$. In both cases $1-\rhoK/\mu_b-\lambda D/m_L\ge\frac12(1-\rhoK/\mu_b)=\varphi$. Apply (a) with
$m=m_L$; then $b+m_L-2=N_L$.

\emph{(c).} The dependence is read off the formula. Under (K), $\bar z>0$ and $\lambda>0$, so
$x_*:=2\lambda(1+4E[T])\bar z/(1-\rhoK/\mu_b)>0$ and $\lceil x_*\rceil\ge1$. Also $x_L:=2\lambda D/(1-\rhoK/\mu_b)\le
x_*$, since $E[T]-1<1+4E[T]$. Hence $m_L=\max(1,\lceil x_L\rceil)\le\lceil x_*\rceil$ and $N_L\le b-2+\lceil x_*\rceil
=N_*$.
\end{proof}

\paragraph{Good instants.}

\begin{lemma}[The time with an old tool call in progress\twin{A:LF-Lem4}]\label{A:LF-Lem4}
\qstatus{LOWERFMLEM}{(}{.) }Assume (K$_{\rm fm}$) and any server of the construction. (Only these parts are used: the arrival
part of (K$_{\rm fm}$); the independence of the fresh turn counts from the fresh tool times; that the fresh tool times $Z_{l,k}$
are i.i.d.\ with law $P_Z$, $\bar z<\infty$, over all fresh labels $l$ and turns $k$; and that every tool time is finite
almost surely.) For a fresh label $l$ and $A\ge0$ let $Y^A_l=\sum_{1\le k<T_l}(Z_{l,k}-A)^+$, let $\mathcal C^{ib}$ be
the finite set of indices $(j,k)$, $1\le k<T_j$, of the initial and burst sessions, and let
\[
\begin{aligned}
O_A(t)=\{u\in[\sigma_0,t]:{}&\text{some tool call in progress}\\
&\text{at $u$ has age}>A\}.
\end{aligned}
\]
\begin{itemize}
\item[(b)] On every locally finite path, for all $t\ge0$ and $A\ge0$: $\displaystyle|O_A(t)|\le\sum_{c\in\mathcal C^{ib}
  \setminus\mathcal C_0}(Z_c-A)^++\sum_{l\le N(t)}Y^A_l$.
\item[(c)] For every $A\ge0$, almost surely $\displaystyle\limsup_{t\to\infty}|O_A(t)|/t\le\lambda E[T-1]\,
  E[(Z-A)^+]$.
\end{itemize}
\end{lemma}
The lemma's part (a) and the first two claims of its part (c), the bound on $\int_0^tn_{\rm tool}$ and on the time with
at least $m$ sessions in tool calls, are Theorem~\ref{A:LL-Thm2}(a) to (c) and are not repeated; the letters (b), (c)
are kept so that the lemma is cited by its parts.

\begin{proof}
(b) Let $u\in O_A(t)$. Since $u\ge\sigma_0$, no initial tool call is in progress at $u$, so the tool call $c$ in
progress at $u$ with age $>A$ is not in $\mathcal C_0$, and $L_c+A<u<\Gamma_c=L_c+Z_c$ with $L_c\le u\le t$. Hence
$O_A(t)$ is contained in the union of the intervals $(L_c+A,L_c+Z_c)$ over $c\in\mathcal C^{ib}\setminus\mathcal C_0$
and over $c=(l,k)$ with $l\le N(t)$, $k<T_l$ (a tool call $(l,k)$ starts only if $k<T_l$, and a fresh session with a
tool call started by $t$ arrived by $t$). The interval of $c$ has length $(Z_c-A)^+$. On a locally finite path $O_A(t)$
is a finite union of intervals, so it is measurable, and (b) follows.

(c) The vectors $(T_l,Z_{l,1},\dots,Z_{l,K-1})$, $l\ge1$, are i.i.d.: the $T_l$ are i.i.d., the vectors
$(Z_{l,k})_{k<K}$ are i.i.d.\ across fresh labels by the tool-time clause of (K$_{\rm fm}$), and the turn-count and
tool-time families are independent by (P5). So $(Y^A_l)$ is an i.i.d.\ sequence, with mean
$E[Y^A_1]=\sum_{k=1}^{K-1}P(T>k)\,E[(Z-A)^+]=E[T-1]\,E[(Z-A)^+]$, by the independence of $T_1$ and $Z_{1,k}$; it is
finite. By the strong law, $\frac1n\sum_{l\le n}Y^A_l\to E[Y^A_1]$ almost surely. Also $N(t)/t\to\lambda$ and
$N(t)\to\infty$ almost surely. Hence $\frac1t\sum_{l\le N(t)}Y^A_l=\frac{N(t)}t\cdot\frac1{N(t)}\sum_{l\le N(t)}Y^A_l
\to\lambda E[T-1]E[(Z-A)^+]$ almost surely (the sum is 0 when $N(t)=0$). The first sum in (b) is finite almost surely,
since $\mathcal C^{ib}$ is finite and every tool time is finite almost surely, and it does not depend on $t$. Dividing
(b) by $t$ gives (c).
\end{proof}

\begin{lemma}[Good instants have lower density at least $\varphi$\twin{A:LF-Lem5}]\label{A:LF-Lem5}
\qstatus{LOWERFMLEM}{(}{.) }Assume (K$_{\rm fm}$), (I), (C), (R$_{\rm loc}$), (Sat$^m$) and ($\rho$). Then almost surely
clauses (a) and (b) of Theorem~\ref{A:LF-Thm1} hold, and
\[
\liminf_{t\to\infty}\frac1t\big|\mathrm{Good}_{N_g,A_g}\cap[0,t]\big|\ge\varphi .
\]
\end{lemma}

\begin{proof}
\emph{Clauses (a) and (b).} (Sat$^m$) contains (Sat$^m$-b), so clause (a) is Theorem~\ref{A:LL-Thm1}(b), and clause (b)
is Theorem~\ref{A:LL-Thm3}(b), whose $m_L$ and $N_L$ are those of the constants above.

\emph{Good instants.} Write $\mathrm{Good}=\mathrm{Good}_{N_g,A_g}$. An instant $u\in[0,t]$ is not in Good only if
$u<t_*$, or $n(u)>N_g$, or $u\ge t_*$ and some tool call in progress at $u$ has age $>A_g$. If $\outreq(u)\le b-1$ and
$n_{\rm tool}(u)\le m_g-1$, then $n(u)\le b+m_g-2=N_g$; so $n(u)>N_g$ implies $\outreq(u)\ge b$ or $n_{\rm tool}(u)\ge
m_g$. And $u\ge t_*\ge\sigma_0$ with an old tool call in progress means $u\in O_{A_g}(t)$. So
\[
\begin{aligned}
[0,t]\setminus\mathrm{Good}\subseteq{}&[0,t_*)\cup\{u\le t:\outreq(u)\ge b\}\\
&\cup\{u\le t:n_{\rm tool}(u)\ge m_g\}\cup O_{A_g}(t).
\end{aligned}
\]
Almost surely $t_*<\infty$ (it is the maximum of $t_B$ and $\sigma_0$). By clause (a), Theorem~\ref{A:LL-Thm2}(c) with
$m=m_g$, and Lemma~\ref{A:LF-Lem4}(c) with $A=A_g$, the upper density of the right side is at most
\[
\begin{aligned}
&\frac{\rhoK}{\mu_b}+\frac{\lambda D}{m_g}+\lambda E[T-1]E[(Z-A_g)^+]\\
&\qquad\le\frac{\rhoK}{\mu_b}+\frac14\Big(1-\frac{\rhoK}{\mu_b}\Big)+\frac14\Big(1-\frac{\rhoK}{\mu_b}\Big),
\end{aligned}
\]
by the choices of $m_g$ and $A_g$. The upper density of a finite union is at
most the sum of the upper densities. So the lower density of Good is at least $1-\rhoK/\mu_b-\frac12(1-\rhoK/\mu_b)
=\varphi$.
\end{proof}

\subsection{Lower side II: emptying, hits and a random initial state}\label{A:sub-A6}

This sub-section proves clauses (c) to (e) of Theorem~\ref{A:LF-Thm1}. Attempts to empty the system are made only at
good instants, at which every tool call in progress is younger than a fixed age. At such an instant each pending tool
call ends soon with conditional probability at least $\frac12$, whatever the tool-time law (Lemma~\ref{A:LF-Lem8}), and
the conditional law at a stopping time is reached from deterministic times through Lemmas~\ref{A:LF-Lem6}
and~\ref{A:LF-Lem7} of App.~\ref{A:sub-A4}. No step uses a uniform bound on residual tool times; heavy tails are allowed.

\paragraph{Event times and pending tool calls.}
Let $\vartheta_0=0$ and $\vartheta_{j+1}=\inf\{u>\vartheta_j:\text{some event occurs at time }u\}$. Almost surely
infinitely many events occur (every Poisson arrival is an event and $N(t)\to\infty$), and finitely many in bounded time
(Lemma~\ref{A:LL-FactLF}; it rests on the count of requests, not on the rates). So every $\vartheta_j$ is finite, the
infimum is attained, $\vartheta_j\uparrow\infty$, and no event occurs in $(\vartheta_j,\vartheta_{j+1})$:
$X(u)=X(\vartheta_j)$ for $u\in[\vartheta_j,\vartheta_{j+1})$. Each $\vartheta_j$ is an $(\mathcal F_t)$-stopping time:
$\{\vartheta_j\le t\}$ is the event that at least $j$ distinct times in $(0,t]$ carry an event, which is read from the
path up to $t$. $X(\vartheta_j)$ is $\mathcal F_{\vartheta_j}$-measurable ($u\mapsto X(u)$ is right-continuous and
adapted, hence progressive). Every finite $L_c$ is 0 or the time of a completion, and every finite $\Gamma_c$ is the time
of a send; both are event times. A tool call $c$ is \emph{in progress} at $t$ on $\{L_c\le t<\Gamma_c\}$, \emph{not
started} on $\{L_c>t\}$ (this includes $L_c=\infty$) and \emph{ended} on $\{\Gamma_c\le t\}$; its residual $R_c(t)$ is
$\Gamma_c-t$ in the first case and $Z_c$ in the second (App.~\ref{A:sub-A1} and~\ref{A:sub-A4}). For $u\ge0$, the list of \emph{pending tool
calls} $\mathcal C^{\rm p}_u$ is the list, in the order (label, $k$), of the indices $(j,k)$ with $j$ present at $u$,
$1\le k<T_j$ and $\Gamma_{(j,k)}>u$. It has at most $n(u)(K-1)$ entries. For an initial session it also lists the
indices of its turns before time 0, for which $L_c=\Gamma_c=+\infty$; they are never in progress and only lower the
bounds below.

\begin{lemma}[A residual bound at bounded ages\twin{A:LF-Lem8}]\label{A:LF-Lem8}
\qstatus{LOWERFMLEM}{(}{.) }Let $A\ge0$. The set $\{r\ge A:\bar G_>(r)\le\frac12\bar G_>(A)\}$ is a closed half-line
$[r_A,\infty)$ with $A\le r_A<\infty$, and:
\begin{itemize}
\item[(a)] $P(Z\le r_A)\ge\frac12$;
\item[(b)] $\nu_\theta([0,r_A])\ge\frac12$ for every $\theta\in[0,A]$, where $\nu_\theta$ is the law of $Z-\theta$ given
  $Z>\theta$ ($\nu_\theta=\delta_0$ when $\bar G_>(\theta)=0$; App.~\ref{A:sub-A4}).
\end{itemize}
\end{lemma}

\begin{proof}
The set is non-empty: if $\bar G_>(A)=0$ it contains $A$; if $\bar G_>(A)>0$ it contains every large $r$, since $\bar
G_>(r)\to0$. It is a half-line because $\bar G_>$ is non-increasing, and it contains its infimum because $\bar G_>$ is
right-continuous.

(a) $P(Z\le r_A)=1-\bar G_>(r_A)\ge1-\frac12\bar G_>(A)\ge\frac12$.

(b) Let $\theta\in[0,A]$. If $\bar G_>(\theta)=0$, then $\nu_\theta=\delta_0$ and $\nu_\theta([0,r_A])=1$. Otherwise
$\nu_\theta([0,r_A])=P(\theta<Z\le\theta+r_A)/\bar G_>(\theta)=1-\bar G_>(\theta+r_A)/\bar G_>(\theta)$. If
$\bar G_>(A)>0$: $\bar G_>(\theta+r_A)\le\bar G_>(r_A)\le\frac12\bar G_>(A)\le\frac12\bar G_>(\theta)$, as $\bar G_>$
is non-increasing and $\theta\le A$. If $\bar G_>(A)=0$: $\theta+r_A\ge r_A\ge A$, so $\bar G_>(\theta+r_A)=0$. In both
cases $\nu_\theta([0,r_A])\ge\frac12$.
\end{proof}

\begin{lemma}[Good instants: structure and hitting times\twin{A:LF-Lem9}]\label{A:LF-Lem9}
\qstatus{LOWERFMLEM}{(}{.) }Assume (K$_{\rm fm}$) and a server of the class $\mathfrak X_0$ (App.~\ref{A:sub-A2}). Fix an
integer $N\ge0$ and $A\ge0$, and write $\mathrm{Good}=\mathrm{Good}_{N,A}$. Consider a path on which events are locally
finite and infinitely many, so that the event times $\vartheta_j$ increase to $\infty$ and $X(u)=X(\vartheta_j)$ for
$u\in[\vartheta_j,\vartheta_{j+1})$.
\begin{itemize}
\item[(a)] For every $j\ge0$, $\mathrm{Good}\cap[\vartheta_j,\vartheta_{j+1})$ is empty or an interval that contains
  $\vartheta_j$.
\item[(b)] Let $v\in[0,\infty)$ with $\mathrm{Good}\cap[v,\infty)\ne\emptyset$, and put
  $h_{\rm Good}(v)=\inf(\mathrm{Good}\cap[v,\infty))$. Then $h_{\rm Good}(v)\in\mathrm{Good}$. If $v\in\mathrm{Good}$,
  then $h_{\rm Good}(v)=v$; otherwise $h_{\rm Good}(v)$ is the least $\vartheta_j>v$ that lies in Good.
\item[(c)] For every stopping time $v$, the event $\{v<\infty,\ v\in\mathrm{Good}\}$ lies in $\mathcal F_v$, and
  $h_{\rm Good}(v)$ is a stopping time (with $h_{\rm Good}(v)=\infty$ when $v=\infty$ or
  $\mathrm{Good}\cap[v,\infty)=\emptyset$).
\end{itemize}
\end{lemma}

\begin{proof}
(a) First, $t_*$ is one of the $\vartheta_i$: $\sigma_0$ is 0 or the time of the send that ends an initial tool call,
and $t_B$ is 0 or the time of a burst arrival. Fix $j$ and $u\in[\vartheta_j,\vartheta_{j+1})$.
(i) $u\ge t_*$ if and only if $\vartheta_j\ge t_*$, as no $\vartheta_i$ lies in $(\vartheta_j,u]$.
(ii) $n(u)=n(\vartheta_j)$.
(iii) The tool calls in progress at $u$ are those in progress at $\vartheta_j$; call this set $C_j$. Indeed every $L_c$
and $\Gamma_c$ is 0, $+\infty$ or an event time, so $L_c\le u$ if and only if $L_c\le\vartheta_j$, and $\Gamma_c>u$ if
and only if $\Gamma_c>\vartheta_j$.
Let $\underline L_j=\min\{L_c:c\in C_j\}$ ($+\infty$ if $C_j=\emptyset$). The age condition at $u$ reads $u\le A+
\underline L_j$. So $\mathrm{Good}\cap[\vartheta_j,\vartheta_{j+1})=[\vartheta_j,\vartheta_{j+1})\cap[\vartheta_j,A+
\underline L_j]$ when $\vartheta_j\ge t_*$ and $n(\vartheta_j)\le N$, and it is empty otherwise. In the first case it is
empty or contains $\vartheta_j$.

(b) If $v\in\mathrm{Good}$, then $h_{\rm Good}(v)=v$. Otherwise let $i$ be the index with $v\in[\vartheta_i,
\vartheta_{i+1})$. By (a), $\mathrm{Good}\cap[v,\vartheta_{i+1})=\emptyset$: an element $u$ of it would give
$[\vartheta_i,u]\subseteq\mathrm{Good}$, so $v\in\mathrm{Good}$. Hence $\mathrm{Good}\cap[v,\infty)=\bigcup_{j>i}
\mathrm{Good}\cap[\vartheta_j,\vartheta_{j+1})$. Each non-empty piece contains its $\vartheta_j$, by (a). So the set of
$j>i$ with $\vartheta_j\in\mathrm{Good}$ is non-empty. Its least element $j_0$ exists, $\vartheta_{j_0}\in\mathrm{Good}$,
and every element of $\mathrm{Good}\cap[v,\infty)$ is at least $\vartheta_{j_0}$. So $h_{\rm Good}(v)=\vartheta_{j_0}$.
Every $\vartheta_j>v$ has $j>i$.

(c) Let $\Xi_j=\{\vartheta_j\ge t_*,\ n(\vartheta_j)\le N\}$. It lies in $\mathcal F_{\vartheta_j}$: $\vartheta_j$ is a
stopping time and $X(\vartheta_j)$ is $\mathcal F_{\vartheta_j}$-measurable; $\sigma_0$ is a stopping time, so
$\{\sigma_0\le\vartheta_j\}\in\mathcal F_{\vartheta_j}$; $t_B$ is deterministic. Also $\underline L_j$ is
$\mathcal F_{\vartheta_j}$-measurable: it is read from the path up to $\vartheta_j$, since the start of a tool call in
progress at $\vartheta_j$ is the time of a completion at or before $\vartheta_j$. By the proof of (a),
\[
\begin{aligned}
&\{v<\infty,\ v\in\mathrm{Good}\}\\
&\quad=\bigcup_{j\ge0}\Big(\{\vartheta_j\le v<\vartheta_{j+1}\}\cap\Xi_j\cap\{v\le A+\underline L_j\}\Big).
\end{aligned}
\]
For stopping times $\sigma$ and $v$ the following are standard \citep[see][Ch.~1]{karatzas1991brownian}: for $B\in\mathcal F_\sigma$,
$B\cap\{\sigma\le v\}\in\mathcal F_v$; $\{v<\sigma\}\in\mathcal F_v$; and, for $\xi$ $\mathcal F_\sigma$-measurable with
values in $[0,\infty]$ and every rational $q$, $\{\xi>q\}\cap\{\sigma\le v\}\in\mathcal F_v$ (the first fact with
$B=\{\xi>q\}$). $\{v\le A+\underline L_j\}$ is the intersection over rational $q$ of $\big(\{q\ge v-A\}\cup\{\underline
L_j>q\}\big)$, and $\{q\ge v-A\}=\{v\le q+A\}$ lies in $\mathcal F_v$; hence, with the third fact at $\sigma=\vartheta_j$,
$\xi=\underline L_j$, $\{\vartheta_j\le v\}\cap\{v\le A+\underline L_j\}$ lies in $\mathcal F_v$. With $\sigma=
\vartheta_j$ and $\vartheta_{j+1}$, each set in the union lies in $\mathcal F_v$. So $\{v<\infty,\ v\in\mathrm{Good}\}
\in\mathcal F_v$, and in particular $\{\vartheta_j\in\mathrm{Good}\}\in\mathcal F_{\vartheta_j}$. By (b),
\[
\begin{aligned}
\{h_{\rm Good}(v)\le t\}={}&\big(\{v\le t\}\cap\{v\in\mathrm{Good}\}\big)\\
&\cup\bigcup_{j\ge1}\big(\{v<\vartheta_j\}\cap\{\vartheta_j\in\mathrm{Good}\}\\
&\qquad\qquad\cap\{\vartheta_j\le t\}\big),
\end{aligned}
\]
and each set on the right lies in $\mathcal F_t$. So $h_{\rm Good}(v)$ is a stopping time. Paths that are not locally
finite or have finitely many events form a null set, and every subset of it is in every $\mathcal F_t$ by the completion
of the filtration.
\end{proof}

\begin{lemma}[Emptying from a good instant\twin{A:LF-Lem10}]\label{A:LF-Lem10}
\qstatus{LOWERFMLEM}{(}{.) }Assume (K$_{\rm fm}$), (I), (C), (R$_{\rm loc}$) and (Sat$^m$-1). Fix an integer $N\ge0$ and
$A\ge0$, and put
\begin{gather*}
r=r_{A+1},\qquad s=\frac{N\Wmax}{\mu_1}+N(K-1)(r+1)+1,\\
\delta_E(N,A)=2^{-N(K-1)}e^{-\lambda s}.
\end{gather*}
Let $\tau$ be a stopping time, $\mathcal G_\tau=\{\tau<\infty,\ \tau\in\mathrm{Good}_{N,A}\}$ (in $\mathcal F_\tau$ by
Lemma~\ref{A:LF-Lem9}(c)), and $\varepsilon_\tau=\inf\{u\ge\tau:n(u)=0\}$ (a stopping time; the infimum is attained
when finite, by right-continuity). Then
\[
P\big(\varepsilon_\tau\le\tau+s\mid\mathcal F_\tau\big)\ge\delta_E(N,A)\qquad\text{almost surely on }\mathcal G_\tau .
\]
\end{lemma}

\begin{proof}
\emph{Step 1 (deterministic times).} Fix $d\ge0$. Put $\mathcal G'_d=\{d\in\mathrm{Good}_{N,A+1}\}$, which lies in
$\mathcal F_d$ by Lemma~\ref{A:LF-Lem9}(c) with $v=d$, and
\[
\begin{aligned}
Q'_d={}&\{\Pi_d\text{ has no epoch in }(0,s]\}\\
&\cap\{R_c(d)\le r\text{ for every entry $c$ of }\mathcal C^{\rm p}_d\}.
\end{aligned}
\]
\emph{Claim:} for every $\mathcal E'\in\mathcal F_d$,
\begin{equation}\label{A:LF-eq101}
P(\mathcal E'\cap\mathcal G'_d\cap Q'_d)\ge\delta_E(N,A)\,P(\mathcal E'\cap\mathcal G'_d).
\end{equation}
The list $\mathcal C^{\rm p}_d$ is $\mathcal F_d$-measurable: the present sessions are read from $X(d)$, their turn
counts are revealed at their arrivals, and whether $\Gamma_{(j,k)}>d$ is read from the path up to $d$. On
$\mathcal G'_d$: (i) $d\ge t_*\ge\sigma_0$, so every initial tool call has $\Gamma_c\le\sigma_0\le d$ and is not an
entry of $\mathcal C^{\rm p}_d$; (ii) every entry $c$ of $\mathcal C^{\rm p}_d$ has $\Gamma_c>d$, so it is in progress or
not started at $d$; (iii) an entry in progress at $d$ has age at most $A+1$; (iv) $|\mathcal C^{\rm p}_d|\le
n(d)(K-1)\le N(K-1)$. By (i) and (ii), Lemma~\ref{A:LF-Lem6}(b) applies to the list $\mathcal C^{\rm p}_d$ with the
event $\mathcal E'\cap\mathcal G'_d$, $g=\mathbf 1_{[0,r]}$ and $f=\mathbf 1\{$no epoch in $(0,s]\}$, for which
$E[f(\Pi)]=e^{-\lambda s}$:
\[
P(\mathcal E'\cap\mathcal G'_d\cap Q'_d)=e^{-\lambda s}\,E\Big[\mathbf 1_{\mathcal E'\cap\mathcal G'_d}\prod_{c\in
\mathcal C^{\rm p}_d}\kappa_c\Big].
\]
For an entry in progress, $\kappa_c=\nu_{d-L_c}([0,r])\ge\frac12$ by (iii) and Lemma~\ref{A:LF-Lem8}(b), applied with
$A+1$ in place of $A$ (recall $r=r_{A+1}$). For an entry not started, $\kappa_c=P(Z\le r)\ge\frac12$ by
Lemma~\ref{A:LF-Lem8}(a). With (iv), the product is at least $2^{-N(K-1)}$, which proves \eqref{A:LF-eq101}.

\emph{Step 2 (the stopping time).} Let $\tau_m=2^{-m}\lceil2^m\tau\rceil$ on $\{\tau<\infty\}$ and
\[
\begin{aligned}
Q_\tau={}&\{\Pi_\tau\text{ has no epoch in }(0,s]\}\\
&\cap\{R_c(\tau)\le r+1\text{ for every entry $c$ of }\mathcal C^{\rm p}_\tau\},\\
D_m={}&\{\tau<\infty,\ \text{no event of $X$ lies in }(\tau,\tau_m]\}.
\end{aligned}
\]
Apply Lemma~\ref{A:LF-Lem7}(a) with $\mathcal G=\mathcal G_\tau$, $\mathcal G'_{m,d}=\mathcal G'_d$, $Q'_{m,d}=Q'_d$,
$Q=Q_\tau$ and $\delta=\delta_E(N,A)$. Its hypothesis~\eqref{A:LF-71} is \eqref{A:LF-eq101}. By local finiteness,
$\mathbf 1_{D_m}\to1$ almost surely on $\{\tau<\infty\}$. For its inclusions~\eqref{A:LF-72}, fix $d$ and a path in
$\mathcal G_\tau\cap D_m\cap\{\tau_m=d\}$. No event lies in $(\tau,d]$, so $X(d)=X(\tau)$, and every $L_c$ and
$\Gamma_c$ (each 0, $+\infty$ or an event time) lies outside $(\tau,d]$. Also $0\le d-\tau<2^{-m}\le\frac12$. Hence:
\begin{itemize}
\item $d\ge\tau\ge t_*$, and $n(d)=n(\tau)\le N$;
\item the tool calls in progress at $d$ are those in progress at $\tau$, and their ages at $d$ exceed those at $\tau$ by
  $d-\tau\le\frac12$, so they are at most $A+1$. So $\mathcal G'_d$ holds;
\item $\mathcal C^{\rm p}_d=\mathcal C^{\rm p}_\tau$: the present sessions and their turn counts are the same, and
  $\Gamma_c>d$ if and only if $\Gamma_c>\tau$;
\item for an entry $c$ in progress at $\tau$, $R_c(\tau)=\Gamma_c-\tau=R_c(d)+(d-\tau)$; for an entry not started at
  $\tau$, $L_c>d$ and $R_c(\tau)=Z_c=R_c(d)$;
\item no Poisson epoch lies in $(\tau,d]$.
\end{itemize}
So $Q'_d$ implies that no epoch lies in $(\tau,d+s]\supseteq(\tau,\tau+s]$ and that $R_c(\tau)\le r+\frac12$ for every
entry of $\mathcal C^{\rm p}_\tau$: that is, $Q_\tau$. Lemma~\ref{A:LF-Lem7}(a) gives $P(Q_\tau\mid\mathcal F_\tau)\ge
\delta_E(N,A)$ almost surely on $\mathcal G_\tau$.

\emph{Step 3 (on $\mathcal G_\tau\cap Q_\tau$ the system empties by $\tau+s$).} Fix a path in $\mathcal G_\tau\cap
Q_\tau$. No session arrives in $(\tau,\tau+s]$: there is no Poisson epoch, and no burst after $t_B\le t_*\le\tau$. So
every session present at a time in $[\tau,\tau+s]$ was present at $\tau$. Suppose $n(u)\ge1$ for every
$u\in[\tau,\tau+s]$. Every $u\in[\tau,\tau+s)$ is of one of three kinds.
\begin{enumerate}
\item \emph{Some request runs.} By (Sat$^m$-1), $\sigmam(u)\ge\mu_1$ there. So $\mu_1$ times the measure of these
  instants is at most $\int_\tau^{\tau+s}\sigmam(u)\,du\le\tilde V^m(\tau)+A^m(\tau,\tau+s]=\tilde V^m(\tau)$
  (\eqref{A:LL-eqWorkInt}, pathwise under (C); no arrivals). Each present session contributes at most $\Wmax$ to
  $\tilde V^m(\tau)$, so the measure is at most $N\Wmax/\mu_1$.
\item \emph{Some request waits and none runs.} Measure 0, by the argument of Step 2 of the proof of
  Theorem~\ref{A:LL-Thm1} ((I), $\Emax\le\poolM$, local finiteness).
\item \emph{No request is outstanding.} Then every present session is in a tool call, and at least one is present. Take
  one, $j$, in its tool call $c=(j,k)$ in progress at $u$. Then $k<T_j$, $\Gamma_c>u\ge\tau$, and $j$ was present at
  $\tau$, so $c$ is an entry of $\mathcal C^{\rm p}_\tau$. And $u\in[\max(\tau,L_c),\Gamma_c)$, an interval of length
  $R_c(\tau)\le r+1$ (it is $\Gamma_c-\tau$ if $L_c\le\tau$, and $Z_c$ if $L_c>\tau$). So the instants of this kind have
  measure at most $|\mathcal C^{\rm p}_\tau|(r+1)\le N(K-1)(r+1)$.
\end{enumerate}
The three kinds cover $[\tau,\tau+s)$, of measure $s$, but their total measure is at most $N\Wmax/\mu_1+N(K-1)(r+1)=
s-1<s$. This is a contradiction. So $n(u)=0$ for some $u\in[\tau,\tau+s]$, that is $\varepsilon_\tau\le\tau+s$.

\emph{Conclusion.} $\mathcal G_\tau\cap Q_\tau\subseteq\{\varepsilon_\tau\le\tau+s\}$, so almost surely on $\mathcal
G_\tau$, $P(\varepsilon_\tau\le\tau+s\mid\mathcal F_\tau)\ge P(Q_\tau\mid\mathcal F_\tau)\ge\delta_E(N,A)$.
\end{proof}

\begin{lemma}[A hit from an empty state\twin{A:LF-Lem11}]\label{A:LF-Lem11}
\qstatus{LOWERFMLEM}{(}{.) }Assume (K$_{\rm fm}$), (I), (C), (R$_{\rm loc}$), (Sat$^m$-1) and (G$_2$). Let $r_0\ge0$ with
$p_0=P(Z\le r_0)>0$. Let $\varepsilon$ be a stopping time, $\iota=N(\varepsilon)+1$ (the label of the next Poisson
arrival), $a$ and $a'$ the first and second Poisson epochs after $\varepsilon$, and
\[
\begin{aligned}
Q_2={}&\{a-\varepsilon<1\}\cap\{T_\iota\ge2\}\cap\{Z_{\iota,1}\le r_0\}\\
&\cap\{a'-a>c^m_1/\mu_1+r_0\}.
\end{aligned}
\]
\begin{itemize}
\item[(a)] Almost surely on $\{\varepsilon<\infty\}$, $P(Q_2\mid\mathcal F_\varepsilon)\ge\delta_H(r_0):=
  (1-e^{-\lambda/2})\,G_2\,p_0\,e^{-\lambda(c^m_1/\mu_1+r_0)}$.
\item[(b)] On $\{\varepsilon<\infty,\ \varepsilon\ge t_B,\ n(\varepsilon)=0\}\cap Q_2$, the follow-up $(\iota,2)$ is
  admitted with a hit at a time in $(\varepsilon,\varepsilon+1+c^m_1/\mu_1+r_0)$.
\end{itemize}
\end{lemma}

\begin{proof}
(a) Apply Lemma~\ref{A:LF-Lem7}(a) with $\tau=\varepsilon$, $\mathcal G=\{\varepsilon<\infty\}$,
$\mathcal G'_{m,d}=\Omega$, $Q=Q_2$, $\delta=\delta_H(r_0)$, and
\[
\begin{aligned}
Q'_{m,d}=Q'_d={}&\{\text{first gap of }\Pi_d<\tfrac12\}\\
&\cap\{\text{first mark of }\Pi_d\ge2\}\\
&\cap\{Z_{N(d)+1,1}\le r_0\}\\
&\cap\{\text{second gap of }\Pi_d>c^m_1/\mu_1+r_0\},\\
D_m={}&\{\varepsilon<\infty,\ \text{no Poisson epoch in }(\varepsilon,\tau_m]\},
\end{aligned}
\]
with $\tau_m$ the dyadic approximants of $\varepsilon$. (The first gap, first mark and second gap of a marked
configuration are its first epoch, the mark of its first epoch, and the difference of its first two epochs.)

\emph{Hypothesis~\eqref{A:LF-71}.} Let $\mathcal E'\in\mathcal F_d$ and $\ell\ge0$. Apply Lemma~\ref{A:LF-Lem6}(a) with the event
$\mathcal E'\cap\{N(d)=\ell\}$, $n=1$, $c_1=(\ell+1,1)\notin\mathcal C_0$, $g_1=\mathbf 1_{[0,r_0]}$ and
$f(\pi)=\mathbf 1\{$first gap of $\pi<\frac12$, first mark $\ge2$, second gap $>c^m_1/\mu_1+r_0\}$. On
$\{N(d)=\ell\}$ the session with fresh label $\ell+1$ has not arrived by $d$, so $c_1$ has not started at $d$,
$R_{c_1}(d)=Z_{\ell+1,1}$ and $\kappa_1=p_0$. Under the law of $\Pi$, the first gap, the first mark and the second gap
are independent, the two gaps exponential with rate $\lambda$ (mean $1/\lambda$), the mark with the law of $T$. So $E[f(\Pi)]=(1-e^{-\lambda/2})G_2
e^{-\lambda(c^m_1/\mu_1+r_0)}$, and $P(\mathcal E'\cap\{N(d)=\ell\}\cap Q'_d)=\delta_H(r_0)P(\mathcal E'\cap
\{N(d)=\ell\})$. Summing over $\ell$ gives~\eqref{A:LF-71} with equality.

\emph{Inclusions~\eqref{A:LF-72}.} On $D_m\cap\{\tau_m=d\}$: no epoch lies in $(\varepsilon,d]$, so $N(d)=N(\varepsilon)$ and
$N(d)+1=\iota$; the first and second epochs after $d$ are $a$ and $a'$, and the first mark of $\Pi_d$ is $T_\iota$; and
$a-\varepsilon=(a-d)+(d-\varepsilon)<(a-d)+\frac12$. So $Q'_d$ implies $Q_2$. By local finiteness, $\mathbf 1_{D_m}\to1$
on $\{\varepsilon<\infty\}$. Lemma~\ref{A:LF-Lem7}(a) gives (a).

(b) Fix a path in the event.
\begin{itemize}
\item Between $\varepsilon$ and $a$ nothing happens: no session is present at $\varepsilon$, no Poisson epoch lies in
  $(\varepsilon,a)$, no burst comes after $t_B\le\varepsilon$, and every event other than an arrival needs a present
  session.
\item At $a$, $\iota$ arrives and sends turn 1. Nothing runs, so by (I) it is admitted at once. It fits: with nothing
  running every idle item can be evicted, and $e_{\iota,1}\le\Emax\le\poolM$.
\item On $[a,a')$ no other session is present (no other arrival before $a'$), and $\iota$ has one outstanding request.
  So while $(\iota,1)$ runs in $[a,a')$ it is the only request, and by (Sat$^m$-1) $\sigmam\ge\mu_1$. Turn 1 misses and
  has work $c^m_1$, so its miss-valued rate equals its rate. Hence it has received its whole work by $a+c^m_1/\mu_1<a'$:
  it completes at some $L\le a+c^m_1/\mu_1$.
\item $T_\iota\ge2$, so $\iota$ is then in its tool call $(\iota,1)$ until $S=L+Z_{\iota,1}\le a+c^m_1/\mu_1+r_0<a'$.
  It sends $(\iota,2)$ at $S$. Nothing runs at $S$ and no other session is present, so by (I) $(\iota,2)$ is admitted at
  $S$.
\item No other session is present in $(\varepsilon,S]$, and every request of another session completed before
  $\varepsilon<L$. In the notation of Lemma~\ref{A:ST-A1a} for $r=(\iota,2)$: $\mathcal R=\emptyset$, $J=\emptyset$,
  $D^+=0$, and $D^++s_\iota=x_{\iota,1}\le e_{\iota,1}\le\Emax\le\poolM$. Lemma~\ref{A:ST-A1a} (pathwise, either mode,
  any server of the construction, which $X$ is by (K$_{\rm fm}$); $(\iota,2)$ is in its scope because $L$ is an event of
  the process) gives a hit. This also covers $Z_{\iota,1}=0$, when $S=L$.
\item $S>a>\varepsilon$ and $S<\varepsilon+1+c^m_1/\mu_1+r_0$.\qedhere
\end{itemize}
\end{proof}

\paragraph{Proof of clauses (c) to (e) of Theorem~\ref{A:LF-Thm1}.}

\begin{proof}[Proof of Theorem~\ref{A:LF-Thm1}\,(c) to (e)]
Write $\mathrm{Good}=\mathrm{Good}_{N_g,A_g}$ and let $h_{\rm Good}$ be its hitting map (Lemma~\ref{A:LF-Lem9}(b)).

\emph{Step 0 (the probability-one event).} Fix the event of probability one on which all of the
following hold: events are locally finite and infinitely many (Lemma~\ref{A:LL-FactLF}; every Poisson epoch is an event
and $N(t)\to\infty$), and $\sigma_0<\infty$; the conclusions of Lemma~\ref{A:LF-Lem5} (with Lemma~\ref{A:LF-Lem4}(c) at
$A=A_g$); $N(t)/t\to\lambda$ and $\frac1t\sum_{l\le N(t)}(T_l-1)\to\lambda E[T-1]$ (strong law); and the two
applications of Lemma~\ref{A:TS-LemM} in Step 3.

\emph{Step 1 (clauses (a) and (b)).} These are conclusions of Lemma~\ref{A:LF-Lem5}.

\emph{Step 2 (attempts at a positive rate).} Let $\theta'_0=h_{\rm Good}(0)$ and $\theta'_{k+1}=h_{\rm Good}(\theta'_k+
s'_g)$ ($h_{\rm Good}(\infty)=\infty$).
\begin{itemize}
\item By Lemma~\ref{A:LF-Lem9}(c) and induction on $k$, every $\theta'_k$ is a stopping time ($\theta'_k+s'_g$ is one).
  By Lemma~\ref{A:LF-Lem9}(b), $\theta'_k\in\mathrm{Good}$ on $\{\theta'_k<\infty\}$.
\item By Lemma~\ref{A:LF-Lem5}, $|\mathrm{Good}\cap[0,t]|\to\infty$, so Good is unbounded. Hence $\theta'_0<\infty$,
  and if $\theta'_k<\infty$ then $\mathrm{Good}\cap[\theta'_k+s'_g,\infty)\ne\emptyset$ and $\theta'_{k+1}<\infty$. So
  every $\theta'_k$ is finite.
\item Let $J'(t)=\#\{k\ge0:\theta'_k\le t\}$. Since $\theta'_{k+1}\ge\theta'_k+s'_g$, $J'(t)\le1+t/s'_g$.
\end{itemize}
\emph{Claim:} $|\mathrm{Good}\cap[0,t]|\le s'_gJ'(t)$. Let $u\in\mathrm{Good}\cap[0,t]$. Then $\theta'_0\le u$. Let $k$
be the largest index with $\theta'_k\le u$; it exists, since $\theta'_k\ge\theta'_0+ks'_g$. If $u\ge\theta'_k+s'_g$,
then $u$ lies in $\mathrm{Good}\cap[\theta'_k+s'_g,\infty)$, so $\theta'_{k+1}\le u$, against the choice of $k$. So
$u\in[\theta'_k,\theta'_k+s'_g)$, and $\mathrm{Good}\cap[0,t]\subseteq\bigcup_{k<J'(t)}[\theta'_k,\theta'_k+s'_g)$.
With Lemma~\ref{A:LF-Lem5}, $\liminf_tJ'(t)/t\ge\varphi/s'_g$, and $J'(t)\to\infty$.

\emph{Step 3 (successes).} For $k\ge0$ let $\varepsilon^{(k)}=\inf\{u\ge\theta'_k:n(u)=0\}$. It is a stopping time, and
$n(\varepsilon^{(k)})=0$ when it is finite. Let $Q^E_k=\{\varepsilon^{(k)}\le\theta'_k+s_g\}\in\mathcal
F_{\varepsilon^{(k)}}$. Lemma~\ref{A:LF-Lem10} with $N=N_g$ and $A=A_g$ (so $r=r_g$, $s=s_g$ and $\delta_E(N_g,A_g)=
\delta_E$), at $\tau=\theta'_k$, where $\mathcal G_\tau=\{\theta'_k<\infty\}$ by Step 2, gives $P(Q^E_k\mid\mathcal
F_{\theta'_k})\ge\delta_E$ almost surely. Define
\[
\begin{aligned}
E_k&=\{\exists v\in[\theta'_k,\theta'_k+s_g]:\ n(u)=0\ \forall u\in[v,v+1]\},\\
H_k&=\{\text{some follow-up is admitted with a hit}\\
&\qquad\text{at a time in }(\theta'_k,\theta'_k+s'_g]\}.
\end{aligned}
\]
$E_k$ is determined by the path up to $\theta'_k+s_g+1$ and $H_k$ by the path up to $\theta'_k+s'_g$. Since
$\theta'_{k+1}\ge\theta'_k+s'_g>\theta'_k+s_g+1$, both lie in $\mathcal F_{\theta'_{k+1}}$.

\emph{The event $E_k$.} Write $\varepsilon=\varepsilon^{(k)}$. On $Q^E_k$, $n(\varepsilon)=0$ and $\varepsilon\ge
\theta'_k\ge t_*\ge t_B$. If $\Pi_\varepsilon$ has no epoch in $(0,1]$, then no event occurs in $(\varepsilon,
\varepsilon+1]$: there is no arrival (no Poisson epoch, no burst after $t_B$), and a send, an admission, a completion or
an eviction needs a present session. So $n=0$ on $[\varepsilon,\varepsilon+1]$, and $E_k$ holds with $v=\varepsilon$. By
Lemma~\ref{A:LF-Lem7}(b) at $\varepsilon$ with $y=1$, and since $\mathcal F_{\theta'_k}\subseteq\mathcal F_\varepsilon$
and $Q^E_k\in\mathcal F_\varepsilon$,
\[
\begin{aligned}
&P(E_k\mid\mathcal F_{\theta'_k})\\
&\ge E\big[\mathbf 1_{Q^E_k}P(\Pi_\varepsilon\text{ has no epoch in }(0,1]\mid\mathcal F_\varepsilon)\mid\mathcal
F_{\theta'_k}\big]\\
&\ge e^{-\lambda}P(Q^E_k\mid\mathcal F_{\theta'_k})\ge e^{-\lambda}\delta_E .
\end{aligned}
\]

\emph{The event $H_k$} (if $G_2>0$). Apply Lemma~\ref{A:LF-Lem11} at $\varepsilon$ with $r_0=r_g$, for which
$p_0=P(Z\le r_g)\ge\frac12$ by Lemma~\ref{A:LF-Lem8}(a), so that $\delta_H(r_g)\ge\delta_H$. On $Q^E_k\cap
Q_2(\varepsilon)$ we have $\varepsilon<\infty$, $\varepsilon\ge t_B$ and $n(\varepsilon)=0$, so by
Lemma~\ref{A:LF-Lem11}(b) a follow-up is admitted with a hit at a time in $(\varepsilon,\varepsilon+1+c^m_1/\mu_1+r_g)
\subseteq(\theta'_k,\theta'_k+s'_g]$, because $\varepsilon\ge\theta'_k$ and $\varepsilon+1+c^m_1/\mu_1+r_g\le\theta'_k+
s_g+1+c^m_1/\mu_1+r_g<\theta'_k+s'_g$. By Lemma~\ref{A:LF-Lem11}(a),
\[
\begin{aligned}
P(H_k\mid\mathcal F_{\theta'_k})&\ge E\big[\mathbf 1_{Q^E_k}P(Q_2(\varepsilon)\mid\mathcal F_\varepsilon)\mid
\mathcal F_{\theta'_k}\big]\\
&\ge\delta_H\,P(Q^E_k\mid\mathcal F_{\theta'_k})\ge\delta_E\delta_H .
\end{aligned}
\]

\emph{Lemma~\ref{A:TS-LemM}.} Its hypotheses: $\mathcal G_k=\mathcal F_{\theta'_k}$ is a filtration (the $\theta'_k$
increase); $\xi_k=\mathbf 1_{E_k}$ (resp.\ $\mathbf 1_{H_k}$) is $\mathcal G_{k+1}$-measurable; $E[\xi_k^2\mid\mathcal
G_k]\le1$. It gives, almost surely, $\#\{k<k':E_k\}\ge\delta_Ee^{-\lambda}k'-o(k')$ and $\#\{k<k':H_k\}\ge\delta_E
\delta_Hk'-o(k')$.

\emph{Step 4 (counting, and the conclusions).} For $k\le J'(t)-2$, $\theta'_k+s'_g\le\theta'_{k+1}\le t$. On $E_k$ the
unit interval $[v,v+1]$ of empty instants lies in $[\theta'_k,\theta'_k+s_g+1]\subseteq[\theta'_k,\theta'_{k+1})\cap
[0,t]$. On $H_k$ the hit is admitted in $(\theta'_k,\theta'_k+s'_g]\subseteq(\theta'_k,\theta'_{k+1}]\cap[0,t]$. These
sets are disjoint for distinct $k$, so the empty intervals are disjoint and the hits are distinct follow-ups. Hence
\[
\begin{aligned}
\big|\{u\le t:n(u)=0\}\big|&\ge\#\{k\le J'(t)-2:E_k\},\\
\mathrm{Hits}(t)&\ge\#\{k\le J'(t)-2:H_k\}.
\end{aligned}
\]
Since $J'(t)\to\infty$ and $\liminf_tJ'(t)/t\ge\varphi/s'_g$, Step 3 gives $\liminf_t\frac1t|\{u\le t:n(u)=0\}|\ge
\delta_Ee^{-\lambda}\varphi/s'_g=\cemp$ and $\liminf_t\mathrm{Hits}(t)/t\ge\delta_E\delta_H\varphi/s'_g=\chit$. (For
non-negative quantities, $\liminf_t(x_ty_t)\ge\liminf_tx_t\cdot\liminf_ty_t$, applied to $x_t=\#\{k\le J'(t)-2:E_k\}/
(J'(t)-1)$ and $y_t=(J'(t)-1)/t$.) The other parts of (c) and (d):
\begin{itemize}
\item \emph{(c).} If some busy period were infinite, a request would run at every $u\ge a$ for some $a$; then $n(u)\ge1$
  there and $|\{u\le t:n(u)=0\}|\le a$, against $\cemp>0$. At an empty instant no request is outstanding, so the set of
  such instants has lower density at least $\cemp$; it has infinite measure and is unbounded. The system is empty at
  arbitrarily large times.
\item \emph{(d).} The follow-ups sent by $t$, with those outstanding in the initial state counted as sent, belong to
  sessions present at 0 or arrived by $t$; there are at most $(n(0)+B)(K-1)+\sum_{l\le N(t)}(T_l-1)$ of them, so
  $\limsup_t\mathrm{Fol}_s(t)/t\le\lambda E[T-1]$. A follow-up admitted by $t$ was sent by $t$ or is outstanding in the
  initial state, so $\mathrm{Fol}_a\le\mathrm{Fol}_s$. Since $\mathrm{Hits}\le\mathrm{Fol}_a$ and $\mathrm{Hits}(t)\to
  \infty$, the ratios are defined for large $t$, and $\liminf\mathrm{Hits}/\mathrm{Fol}_a\ge\liminf\mathrm{Hits}/
  \mathrm{Fol}_s\ge\chit/(\lambda E[T-1])$, which is positive since $E[T-1]\ge G_2>0$. Infinitely many follow-ups hit.
\end{itemize}

\emph{Step 5 (clause (e)).} Here the initial state $\mathbf s$, now including the initial residuals, is a random element
of a standard Borel space, and the burst times stay deterministic, as clause (e) states. The path is a jointly measurable function
$\Phi(\mathbf s,\xi)$ of $\mathbf s$ and of the other driving data $\xi$, and $\xi$ is independent of $\mathbf s$: each
event is a measurable function of the history before it, of $U$ and of the driving data, so the path is a countable
composition of measurable maps of $(\mathbf s,\xi)$; and the event of each clause is measurable in path space, being
built by countably many operations from the event sequence and the states $X(u)$ at rational $u$. For each fixed
$\mathbf s$, clauses (a) to (d) apply (the server's hypotheses hold from every initial state, as (Path) asks; deterministic residuals are a special case of the tool-time clause of
(K$_{\rm fm}$)), and each clause is a path event of probability one. Its constants do not depend on $\mathbf s$. Fubini
gives probability one for the random initial state, $P(\Phi(\mathbf s_0,\xi)\in E)=\int P(\Phi(\mathbf s,\xi)\in E)
\,P_{\mathbf s_0}(d\mathbf s)=1$.
\end{proof}

\emph{Measurability in Steps 2 and 3.} We use, for stopping times $\sigma$ and $v$, the standard facts
\citep[see][Ch.~1]{karatzas1991brownian}: (M1) for $B\in\mathcal F_\sigma$, $B\cap\{\sigma\le v\}\in\mathcal F_v$; (M2)
$\{v<\sigma\}$ and $\{\sigma\le v\}$ lie in $\mathcal F_\sigma\cap\mathcal F_v$, $\sigma\wedge v$ is
$\mathcal F_v$-measurable, and $\mathcal F_\sigma\subseteq\mathcal F_v$ if $\sigma\le v$; (M3) a right-continuous adapted
process $Y$ is progressive, so $Y(\sigma)$ is $\mathcal F_\sigma$-measurable on $\{\sigma<\infty\}$. $X$ is right-continuous
and adapted, and so is $\mathrm{Hits}$, which counts events of the path. We work on the event of Step~0; its
complement is a null set, and every subset of it lies in every $\mathcal F_t$ by the completion of the filtration. There
$n$ is constant on each $[\vartheta_m,\vartheta_{m+1})$, and the $\vartheta_m$ are stopping times
(App.~\ref{A:sub-A6}).
(i) $\varepsilon^{(k)}$ is $\theta'_k$ on $\{n(\theta'_k)=0\}$ and otherwise the least $\vartheta_j>\theta'_k$ with
$n(\vartheta_j)=0$, so it is attained when finite, and
\[
\begin{aligned}
\{\varepsilon^{(k)}\le t\}={}&\big(\{\theta'_k\le t\}\cap\{n(\theta'_k)=0\}\big)\\
&\cup\bigcup_{j\ge1}\big(\{\theta'_k<\vartheta_j\}\cap\{n(\vartheta_j)=0\}\\
&\qquad\qquad\cap\{\vartheta_j\le t\}\big),
\end{aligned}
\]
which lies in $\mathcal F_t$ by (M1) to (M3). So $\varepsilon^{(k)}$ is a stopping time; the same argument, with $\tau$
for $\theta'_k$, applies to $\varepsilon_\tau$. $Q^E_k=\{\varepsilon^{(k)}\le\theta'_k+s_g\}$ lies in
$\mathcal F_{\varepsilon^{(k)}}$ by (M2).
(ii) Put $\rho=\theta'_k+s_g+1$, a stopping time with $\rho<\theta'_k+s'_g\le\theta'_{k+1}$. $E_k$ holds if and only
if there are indices $i\le l$ such that $n(\vartheta_m)=0$ for $i\le m\le l$ and $w=\max(\vartheta_i,\theta'_k)+1$
satisfies $w\le\rho$ and $\vartheta_l\le w<\vartheta_{l+1}$. Indeed, given such indices, $v=w-1$ lies in
$[\theta'_k,\theta'_k+s_g]$ and $[v,v+1]\subseteq[\vartheta_i,\vartheta_{l+1})$, where $n=0$. Conversely, given $v$, let
$i$ be the index with $\vartheta_i\le v<\vartheta_{i+1}$; then $w\le v+1\le\rho$, and with $l$ the index with
$\vartheta_l\le w<\vartheta_{l+1}$ we have $l\ge i$ and $[\vartheta_i,\vartheta_{l}]\subseteq[\vartheta_i,v+1]$, on
which $n=0$. For fixed $i\le l$, on this event $\vartheta_m\le w\le\rho$ for $m\le l$, so $w$ equals
$\tilde w=\max(\vartheta_i\wedge\rho,\theta'_k)+1$, which is $\mathcal F_\rho$-measurable by (M2); and the event is the
intersection of the sets $\{n(\vartheta_m)=0\}\cap\{\vartheta_m\le\rho\}$, $i\le m\le l$ (in $\mathcal F_\rho$ by (M1)
and (M3)), $\{\tilde w\le\rho\}$, $\{\vartheta_l\wedge\rho\le\tilde w\}$ and
$\big(\{\tilde w<\rho\}\cap\{\tilde w<\vartheta_{l+1}\wedge\rho\}\big)\cup\big(\{\tilde w=\rho\}\cap\{\rho<
\vartheta_{l+1}\}\big)$, each in $\mathcal F_\rho$ by (M2). So $E_k$, a countable union of such events, lies in
$\mathcal F_\rho\subseteq\mathcal F_{\theta'_{k+1}}$.
(iii) $H_k=\{\mathrm{Hits}(\theta'_k+s'_g)>\mathrm{Hits}(\theta'_k)\}$, and by (M2), (M3) both counts are
$\mathcal F_{\theta'_k+s'_g}$-measurable; so $H_k\in\mathcal F_{\theta'_k+s'_g}\subseteq\mathcal F_{\theta'_{k+1}}$.
(iv) $\mathcal C^{\rm p}_d$ and $\underline L_j$ are read from the path up to $d$ and $\vartheta_j$ (Step~1 of the proof
of Lemma~\ref{A:LF-Lem10}; proof of Lemma~\ref{A:LF-Lem9}(c)).

Lemma~\ref{A:LF-Lem6} is proved after its statement; its proof uses of the process only the construction
(item~\ref{A:modelK-con} of Definition~\ref{A:modelK}) and Lemma~\ref{A:LL-FactLF}, so it holds for every member of
the class $\mathfrak X_0$. The measurability fact
that the hitting times of the age-dependent set Good are stopping times attained when finite is proved in full
(Lemma~\ref{A:LF-Lem9}).

%% file: sections/lean/unified_appC_ext.tex
\subsection{Partial prefix matches and a prefix shared by all sessions}\label{PP:sec}

\ModelK{} has one whole-context item per session and no partial matches (item~\ref{A:modelK-item} of
Definition~\ref{A:modelK}). Engines that keep a radix tree or hash blocks of tokens, as SGLang~\citep{zheng2024sglang}
and vLLM~\citep{kwon2023vllm} do, free a cached context from its end and let a follow-up reuse the part that is still
cached, and they store a prefix common to all sessions once. This sub-section shows that, with FCFS admission and no
refresh of idle items as in \modelK{}, neither changes the threshold. In a variant in which eviction cuts idle items
from their ends in LRU order and a follow-up reuses what is left of its own item, at a cost between its hit and miss
costs, Theorem~\ref{thm:threshold} holds at $\mustar\lmiss$ and with the same constants, with ``hit'' read as full
reuse below the threshold, and, in keep mode, above the threshold no follow-up reuses a single token from some time on
(Theorem~\ref{PP:thm}). A prefix of $p$ tokens shared by every request and cached from the start turns the model into
\modelK{} with the pool $\poolM-p$ and the costs of the private parts, so the threshold is the all-miss capacity with
the prefix cached, a different number from the capacity with the cache off (Proposition~\ref{PP:sp}). The order of
eviction is used: under a rule that cuts the longest idle item first, the hit rule and the certificate of the trap
both fail on explicit paths (Remark~\ref{PP:rem-rm}). Admission orders other than send order, such as
longest-prefix-match, are not covered (Remark~\ref{PP:rem-std}). Table~\ref{PP:tab} lists which statements of the
appendices carry over.

\paragraph{The variant.}
\begin{definition}[\ModelK{} with suffix eviction]\label{PP:def}
As Definition~\ref{A:modelK}, with items~\ref{A:modelK-item} and~\ref{A:modelK-lru} and the work rule (C) replaced as
follows. An item is a sequence of tokens; its \emph{cached length} is the number of its first tokens still in the pool.
\begin{enumerate}[label=(\arabic*), ref=(\arabic*), leftmargin=*, itemsep=1pt]
\item\label{PP:def-item} \emph{Items.} When $(j,k)$ completes, $j$'s item is inserted, idle, with cached length
$x_{j,k}$ (in free mode the item of a final turn is not inserted). Its \emph{recency} is the insertion event; nothing
changes it later. At every event state the pool holds the reservations of the running requests and at most one idle item
per session, and (Inv) reads $\sum_{q\ \mathrm{running}}e_q+\sum_{\mathrm{idle\ items}}(\text{cached length})\le\poolM$.
An item whose cached length reaches 0 leaves the pool.
\item\label{PP:def-reuse} \emph{Reuse.} At the admission of a follow-up $r=(i,k+1)$, its \emph{reuse} $\ell_r$ is the
cached length of $i$'s item just before the admission (0 if $i$ has no idle item). These $\ell_r$ tokens leave the idle
set and become part of $r$'s reservation ($\ell_r\le x_{i,k}\le e_{i,k}\le e_{i,k+1}$ by (H1), (H2)). $r$ \emph{hits}
if $\ell_r=s_i=x_{i,k}$ (full reuse) and \emph{reuses nothing} if $\ell_r=0$. Turn~1 has reuse 0.
\item\label{PP:def-evict} \emph{Suffix LRU, (E$_{\rm RM}$).} Then, while (Inv) fails with the new reservation added,
the idle item of least recency among those with positive cached length is cut at its end: if removing all its cached
tokens leaves (Inv) failing, all are removed; otherwise at least the shortfall is removed, the amount being a measurable
function of the state (the shortfall, the shortfall rounded up to a multiple of a block size, or all of them). Each cut
is an eviction event.
\item\label{PP:def-work} \emph{Work, (C$_{\rm pp}$).} For each $k\ge2$ a measurable cost function $c_k(\ell)$ of the
reuse (it may also depend on the session's size vector) has $c^h_k\le c_k(\ell)\le c^m_k$ and $c_k(0)=c^m_k$. A
follow-up $r=(i,k+1)$ has work $w_r=c_{k+1}(\ell_r)$; turn~1 has work $c^m_1$. A request running in the initial state
has its work fixed as in item~\ref{A:modelK-init}. Service, completion, $\sigma$ and
$\sigmam=\sum_q\sigma_q\,c^m_{k(q)}/w_q$ are as in (C) and App.~\ref{A:sub-A1}.
\item\label{PP:def-constr} \emph{Construction.} Item~\ref{A:modelK-con} and App.~\ref{A:sub-A2} read ``reuse and
cuts'' for ``hit decision and evicted items''. A miss-declaration rule may declare $\ell_r=0$ at an admission: the
cached tokens of $r$'s item are then discarded before the cuts, and $r$ gets the work $c^m_{k+1}$.
\end{enumerate}
\end{definition}
\ModelK{} is the member that removes all cached tokens at every cut, with $c_k(\ell)=c^h_k$ for $\ell=s_i$ and
$c^m_k$ otherwise: every item is then whole or absent. Cutting exactly the shortfall is LRU at token granularity, and
rounding up to a block is LRU over blocks in which a context's blocks are freed tail first. In the calibrated model of
App.~\ref{appC1:proxy} the natural cost is $c_k(\ell)=a+b\,(u^m_k-\min(\ell,u^m_k-551))$, with $u^m_k=2000+650(k-1)$ the
prompt of turn $k$: the uncached tokens of the turn, which are 551 on a full reuse. It has $c_k(0)=c^m_k$, and a full
reuse costs the hit cost: the item of turn $k-1$ is $x_{k-1}=2100+650(k-2)=u^m_k-550$, so
$\min(x_{k-1},u^m_k-551)=u^m_k-551$ and $c_k(x_{k-1})=a+551\,b=0.28378$\,s$\,=c^h_k$. (C$_{\rm pp}$) itself does not
ask for this; Lemma~\ref{PP:dom} does.

\begin{lemma}[Eviction order]\label{PP:rm}
In the variant, on every path, no token of an idle item is cut while an idle item of smaller recency has positive
cached length; between its insertion and the admission of its session's next request, the cached length of an item does
not increase.
\end{lemma}
\begin{proof}
Each cut takes the least recent item with positive cached length (\ref{PP:def-evict}). Cached lengths change only at
cuts, which lower them, and at the absorption of~\ref{PP:def-reuse}, which ends the item's stay.
\end{proof}

\paragraph{The hit rule and the certificate.}
The notation is that of App.~\ref{A:sub-A3}: $r=(i,k+1)$ is a follow-up whose previous completion $L$ is an event of the
process, $S$ its send, $A$ its admission, $s_i=x_{i,k}$, and $J$, $q^*_j$, $D^+$, $D^-$, $D^-_{\rm free}$, $F$,
$\mathrm{Out}(S^-)$, $\mathrm{Out}_{\rm nf}(S^-)$ and the lower bounds $\underline x_q$ are as there.

\begin{lemma}[The hit rule with partial reuse]\label{PP:hitrule}
In the variant, either mode, for any server obeying Definition~\ref{PP:def}, on every path:
\begin{enumerate}[label=(\alph*), ref=\thetheorem(\alph*), leftmargin=*, itemsep=1pt]
\item\label{PP:hitrule-a} if $D^++s_i\le\poolM$, then $r$ hits ($\ell_r=s_i$);
\item\label{PP:hitrule-b} in keep mode, if $\ell_r>0$ then $D^-+\ell_r\le\poolM$; in free mode, if $\ell_r>0$ then
$D^-_{\rm free}+\ell_r\le\poolM$. Hence $\ell_r\le(\poolM-D^-)^+$ (resp.\ $(\poolM-D^-_{\rm free})^+$);
\item\label{PP:hitrule-c} in keep mode with $x_q=e_q$ for every request: $r$ hits if and only if $D+s_i\le\poolM$, with
$D=D^+=D^-$, and otherwise $\ell_r\le(\poolM-D)^+<s_i$.
\end{enumerate}
\end{lemma}
\begin{proof}
$i$'s item is inserted at $L$ with cached length $s_i$ and stays idle on $(L,A)$ ($i$'s next admission is that of
$r$); by Lemma~\ref{PP:rm} its cached length is non-increasing there, and $\ell_r$ is its value just before $A$. Step~1
of the proof of Lemma~\ref{A:ST-A1} (FCFS without skipping: requests are admitted in the order $\prec$) holds as
written, since admissions are unchanged.

(a) Suppose a token of $i$'s item is cut at the admission of a request $q$ at an event $u\in(L,A)$; $q\ne r$, since $r$
takes its own cached tokens before any cut. By~\ref{PP:def-evict} the cut is made while (Inv) fails with $e_q$ added,
and every idle item of recency before $L$ has cached length 0 at that moment. No idle item of recency after $L$ has
lost a token by then: by Lemma~\ref{PP:rm} such a cut needs $i$'s item at cached length 0, and that length is positive
until this cut. So, with $\mathrm{Run}(u)$ and $\mathrm{Idle}_L(u)$ as in the proof of Lemma~\ref{A:ST-A1}, the items
of $\mathrm{Idle}_L(u)$ have their full lengths $x$, and $i$'s cached length is at most $s_i$:
\[\textstyle\sum_{p\in\mathrm{Run}(u)}e_p+e_q+\sum_{\mathrm{Idle}_L(u)}x+s_i>\poolM,\]
which is~\eqref{A:ST-A1-1}. The rest of the proof of Lemma~\ref{A:ST-A1}(a) applies word for word: each term other than
$s_i$ belongs to a request of $\mathcal R$, each session $j\ne i$ contributes at most one term (a running session holds
no idle item, since its cached tokens joined its reservation at its admission, and $q$'s own cached tokens were taken
before the cut), and (H1), (H2) bound each term by $e_{q^*_j}$. So $D^++s_i>\poolM$. By contraposition, $D^++s_i\le
\poolM$ implies that no token of $i$'s item is cut in $(L,A)$, so $\ell_r=s_i$.

(b) Suppose $\ell_r>0$, and take $j\in J$ (resp.\ $j\in J\setminus F$). By Lemma~\ref{A:ST-Fact0} and Step~1, $q^*_j$ is
admitted before $A$ and not completed before $L$. Just before $A$, either $q^*_j$ runs and holds $e_{q^*_j}\ge
x_{q^*_j}$, or it completed at an event in $(L,A)$, inserting an item of cached length $x_{q^*_j}$ whose recency is after
$L$. No token of that item has been cut: by Lemma~\ref{PP:rm} a cut of it needs $i$'s item at cached length 0, and that
length is non-increasing on $(L,A)$ and positive just before $A$. It has not been absorbed: $j$'s next request is sent
after $S$ ($q^*_j$ is the latest before $S$), hence admitted after $A$ (Step~1). So just before $A$ the pool holds, for
each such $j$, an object of size at least $x_{q^*_j}$, all distinct, and the $\ell_r$ cached tokens of $i$'s item.
(Inv) gives $D^-+\ell_r\le\poolM$ (resp.\ $D^-_{\rm free}+\ell_r\le\poolM$).

(c) With $x=e$, $D^-=D^+=D$. If $D+s_i\le\poolM$, (a) gives a hit. If $r$ hits, $\ell_r=s_i>0$ and (b) gives
$D+s_i\le\poolM$. Otherwise, by (b), $\ell_r\le(\poolM-D)^+<s_i$.
\end{proof}

\begin{lemma}[No reuse at the send]\label{PP:cert}
Under the hypotheses of Lemma~\ref{PP:hitrule}, in keep mode:
(i) if $\sum_{q\in\mathrm{Out}(S^-)}\underline x_q+s_i>\poolM$, then $r$ does not hit ($\ell_r<s_i$);
(ii) if $\sum_{q\in\mathrm{Out}(S^-)}\underline x_q\ge\poolM$, then $r$ reuses nothing ($\ell_r=0$); in particular
this holds when $x_{\min}\lvert\mathrm{Out}(S^-)\rvert\ge\poolM$.
In free mode the same holds with $\mathrm{Out}_{\rm nf}(S^-)$.
\end{lemma}
\begin{proof}
As in the proof of Lemma~\ref{A:ST-A2b}, every $q\in\mathrm{Out}(S^-)$ is $q^*_j$ for some $j\in J$ (in free mode
$j\notin F$), so $\sum_{\mathrm{Out}(S^-)}\underline x_q\le D^-$ (resp.\ $\le D^-_{\rm free}$). (i) If $r$ hits,
$\ell_r=s_i>0$ and Lemma~\ref{PP:hitrule}(b) gives $D^-+s_i\le\poolM$, a contradiction. (ii) If $\ell_r>0$,
Lemma~\ref{PP:hitrule}(b) gives $D^-\le\poolM-\ell_r<\poolM$, a contradiction.
\end{proof}
The certificate of \modelK{} (Lemma~\ref{A:ST-A2b}) is (i): it rules out a hit, not a partial reuse. The trap needs (ii),
whose condition drops the own size $s_i$ and asks for the pool to be filled by the others alone.

\begin{remark}[The eviction order is used]\label{PP:rem-rm}
Without (E$_{\rm RM}$), Lemma~\ref{PP:hitrule}(a), Lemma~\ref{PP:hitrule}(b) and Lemma~\ref{PP:cert}(ii) fail on
explicit paths; both examples are in keep mode with $x=e$ for every request, and (H1), (H2) and $\Emax\le\poolM$ hold.

\emph{The hit rule (a).} Take $\poolM=10$ and three sessions. A session $g$ has an idle item of 2 tokens, inserted at a
completion before $L$, and sends nothing in $[L,A]$. At $L$ nothing runs, $i$'s turn $k$ (with $e_{i,k}=x_{i,k}=6$)
completes, so $s_i=6$, and the pool holds $2+6=8$. A request $q$ of a third session, with $e_q=x_q=4$, is sent in
$(L,S)$ and admitted at once; then $r$ is sent with $e_{i,k+1}=6$ and admitted at once, while $q$ runs (legal:
$4+6\le10$). Here $\mathcal R=\{q\}$ ($g$ has no request outstanding at $L$ and sends none before $S$), so $D^+=4$ and
$D^++s_i=10\le\poolM$. At $q$'s admission (Inv) needs $2+6+4\le10$, a shortfall of 2. Under (E$_{\rm RM}$) the cut
removes $g$'s item, and at $r$'s admission $4+6=10$: $r$ hits, as Lemma~\ref{PP:hitrule}(a) says. Under the rule ``cut
the longest idle item first'' (by the shortfall), the cut takes 2 tokens of $i$'s item; at $r$'s admission its 4
cached tokens join its reservation, $4+6+2>10$, and the cut removes $g$'s item. So $\ell_r=4<s_i$: no full reuse
although $D^++s_i\le\poolM$.

\emph{The certificate (ii), and the hit rule (b).} Take $\poolM=12$, keep mode, and four sessions. At
$L$ request $q_1$ (a final turn, $e=x=5$) and $q_2$ (a final turn, $e=x=4$) run, and $i$'s turn $k$ completes with
$s_i=3$; the pool holds $5+4+3=12$. Then $q_3$ ($e=x=4$, of a fourth session) is sent and waits ($5+4+4>12$), and $i$
sends $r$ with $e_{i,k+1}=4$, behind $q_3$. So $\sum_{\mathrm{Out}(S^-)}x_q=5+4+4=13\ge\poolM$. Then $q_1$ completes
(item 5) and $q_3$ is admitted, which needs 4 tokens cut; then $q_2$ completes (item 4) and $r$ is admitted. Under
(E$_{\rm RM}$) the first cut takes $i$'s 3 tokens and one of $q_1$'s, and $\ell_r=0$, as Lemma~\ref{PP:cert}(ii) says.
Under the rule ``cut the longest idle item first'', the first cut takes 4 tokens of $q_1$'s item, $i$'s item keeps its 3
tokens, and $r$ hits with $\ell_r=s_i=3$ although the outstanding items of the others exceed the pool; then 1 token of
$q_2$'s item is cut. Here $D^-=5+4+4=13$, so $D^-+\ell_r=16>\poolM$ and Lemma~\ref{PP:hitrule}(b) fails too. (H1), (H2)
and $\Emax=5\le\poolM$ hold.

Everything that rests on the hit rule or the certificate falls with them, so the transfer of
Theorem~\ref{PP:thm} as a whole needs the eviction order. Whether such a rule moves the threshold is not settled here;
the examples show only that this proof does not go through without (E$_{\rm RM}$).
\end{remark}

\begin{table*}[t]
\centering\footnotesize
\caption{Which statements carry over to the variant with suffix eviction (Definition~\ref{PP:def}). ``Unchanged'':
the proof reads as written. ``Through PP'': the proof uses Lemma~\ref{PP:hitrule} or~\ref{PP:cert} in place of the
statement of \modelK{}. ``New quantity'': the statement holds with the change given. ``Argued'': not proved here. With
a shared prefix (Proposition~\ref{PP:sp}) every row holds with the primed pool, sizes and costs.}\label{PP:tab}
\setlength{\tabcolsep}{2pt}
\begin{tabular}{@{}>{\raggedright\arraybackslash}p{0.36\textwidth}>{\raggedright\arraybackslash}p{0.62\textwidth}@{}}
\toprule
statement & in the variant\\
\midrule
Lemmas~\ref{A:T1-TruncAdm}, \ref{A:ST-N}, \ref{A:T1-PathMeas}, \ref{A:UI-Lem0p}, \ref{A:UI-LemT} & unchanged (cuts
read as evictions; $w\ge c_{\min}$)\\
Lemma~\ref{A:ST-A1}(a) & unchanged, as Lemma~\ref{PP:hitrule}(a) (full reuse)\\
Lemma~\ref{A:ST-A1}(b) & new quantity: the reuse $\ell_r$ in place of $s_i$ (Lemma~\ref{PP:hitrule}(b))\\
Lemma~\ref{A:ST-A1}(c) & unchanged for full reuse; otherwise $\ell_r\le(\poolM-D)^+$\\
Lemma~\ref{A:ST-A2b} & unchanged as ``no full reuse''; for ``no reuse'' the new condition
$\sum\underline x_q\ge\poolM$ (Lemma~\ref{PP:cert}(ii))\\
Lemma~\ref{A:LL-FactLF}; the count after Definition~\ref{A:UI-DefXF} &
new constant: $5R(t)$ in place of $4R(t)$, at most one cut that empties nothing per admission (used only for local
finiteness)\\
the other lemmas of App.~\ref{A:sub-A4} & unchanged\\
Theorems~\ref{A:LL-Thm1} to~\ref{A:LL-Thm3}; Lemmas~\ref{A:LF-Lem4}, \ref{A:LF-Lem5}, \ref{A:LF-Lem8} to~\ref{A:LF-Lem10} & unchanged\\
Lemma~\ref{A:LF-Lem11}; Theorem~\ref{A:LF-Thm1}; App.~\ref{A:sub-A7} & through PP (a ``hit'' is full reuse)\\
Lemma~\ref{A:UI-LemCpp} & new quantity: $E^\circ_{t_0}$ with $x_{\min}\lvert\mathrm{Out}^F(S^-)\rvert\ge\poolM$; through PP\\
Lemma~\ref{A:UI-LemEfminf}, Remark~\ref{A:UI-RemEinf}, Proposition~\ref{A:UI-St2} & unchanged constants; trap read as
``no reuse''\\
Corollary~\ref{A:UI-St3}, Proposition~\ref{A:UI-St4}, Corollary~\ref{A:UI-St5ii} & unchanged
($w\in[c^h_k,c^m_k]$)\\
Lemma~\ref{A:T1-StepL0} & unchanged\\
Proposition~\ref{C:G1-Prop}(c), Corollary~\ref{C:G1-Cor32} & through PP (full reuse)\\
Theorem~\ref{thm:cap} & argued, not checked: the hit rule enters through Corollary~\ref{C:G1-Cor32}, which holds; the
rest of its proof was not re-read for uses of $w\in\{c^h_k,c^m_k\}$\\
Lemma~\ref{D:ST-A2c} & through PP (Lemma~\ref{PP:hitrule}(a) in place of Lemma~\ref{A:ST-A1a})\\
first-miss bounds of App.~\ref{app:life} & only through Lemma~\ref{PP:dom}: for a cache-blind server such as (PS)
(Theorem~\ref{D:LT-ThmL2}) and a full reuse at the hit cost, for the first follow-up without full reuse\\
fails & without (E$_{\rm RM}$) the hit rule (a), (b) and the certificate (ii) fail on explicit paths
(Remark~\ref{PP:rem-rm}), so the transfer as a whole needs the eviction order; under LPM admission Step~1 of the hit
rule fails, and nothing here is claimed\\
\bottomrule
\end{tabular}
\end{table*}

\paragraph{The threshold.}
\begin{theorem}[Theorem 1 with partial prefix matches\qstatus{PPTHM}{; }{}]\label{PP:thm}
In the variant of Definition~\ref{PP:def}, read (S$_*$), (Sat$^m$-1), (Sat$^m$-b), (Hi) and (U$_\infty$) with its rates
$\sigma$, $\sigmam$; read ``a follow-up hits'' as full reuse in the lower side, so that $\mathrm{Hits}(t)$ counts the
follow-ups admitted with full reuse; and in the upper side let $\mathcal T_{t_0}$ be the event that no follow-up sent
at a time $>t_0$ reuses a token, with $\mathcal T$, $\mathcal B_{t_0}$, $\mathcal B$ built from it as in
App.~\ref{A:sub-A1}. Then Theorem~\ref{thm:threshold} (in its full form, Theorem~\ref{thm:threshold-full}) and
Theorem~\ref{A:thm1p} hold under their own hypotheses, with the same constants ($N_\epsilon$, $\varphi_\epsilon$, $\cemp$,
$\chit$, $v_\delta$, $\eta$, $C_G$, $C_H$, $a_\delta$, $\Gamma_*$) and at the same threshold $\mustar\lmiss$, with
$\lmiss=1/\sum_kG_kc^m_k$ built from the miss costs.
In particular, if $\lambda>\mustar\lmiss$, in keep mode, almost surely every follow-up sent after
some finite random time reuses nothing and has work $c^m_k$: the reused fraction of the trap is 0, and its work rate is
that of \modelK.
\end{theorem}

\begin{proof}
The proofs of the sub-sections of App.~\ref{app:model} named below use the hit decision in three ways only: through
Lemma~\ref{A:ST-A1}(a) (in Lemma~\ref{A:LF-Lem11}), through the keep-mode form of Lemma~\ref{A:ST-A2b} (in
Lemma~\ref{A:UI-LemCpp}), and through the facts that a request's work lies in $[c^h_k,c^m_k]$, is $c^m_k$ on a miss
and $c^m_1$ for turn~1. The pool enters only through (Inv), FCFS legality and the eviction rule. We go through the sub-sections in order; every line not named below reads as written.

\emph{The construction (App.~\ref{A:sub-A2}).} The state after an event (running requests, waiting requests in the
order $\prec$, reservations, idle items with their cached lengths and recency order) is a measurable function of the
history, and the reuse and the cuts are measurable functions of the state by~\ref{PP:def-reuse}, \ref{PP:def-evict}, so
legality is measurable and the truncated admission rule is defined as there. Lemma~\ref{A:T1-TruncAdm}: (i) is unchanged;
in (ii) an admission removes the session's own cached tokens and cuts until (Inv) holds with the new reservation added,
the loop stopping at the latest when no idle token is left, by condition (b) of legality; a completion releases $e_q$
and inserts at most $x_q\le e_q$, and the session has no other idle item. So (Inv) holds at every event state.
Lemmas~\ref{A:ST-N} and~\ref{A:T1-PathMeas} use only the construction. Lemma~\ref{A:UI-Lem0p} divides each
$c_k(\cdot)$ by $\muhi$. Lemma~\ref{A:UI-LemT}: (i) to (iii) are unchanged, and in (iv) every admitted request has work
at least $c_{\min}$ because $c_k(\ell)\ge c^h_k\ge c_{\min}$.

\emph{The tools (App.~\ref{A:sub-A4}).} Lemma~\ref{A:LL-FactLF} counts an eviction as the removal of an idle item. Here
a cut either empties an item, at most $I_0+R(t)$ times by the same count, or is the last cut of its admission (a cut
that does not empty its item leaves (Inv) holding, by~\ref{PP:def-evict}), at most $R(t)$ times. So the bound reads
$B+N(t)+I_0+5R(t)$, and local finiteness holds. The
paragraph after Definition~\ref{A:UI-DefXF} makes the same count for $X^F$ (``each eviction removes an item that was in
the initial state or was inserted at a completion''); in the variant it reads: each cut that empties an item removes an
item that was in the initial state or was inserted at a completion, and there is at most one cut that empties nothing
and at most one discard per admission; no rate enters, and the count stays finite. No constant of a theorem depends on
these counts. Lemma~\ref{A:UI-LemC} and Lemma~\ref{A:FM-LemC0} use the work bound $w\ge c_{\min}$, which holds. The
other lemmas of App.~\ref{A:sub-A4} use no hit decision and no pool.

\emph{The lower side (Apps.~\ref{A:sub-A5}, \ref{A:sub-A6} and~\ref{A:sub-A7}).} Step~2 of the proof of Theorem~\ref{A:LL-Thm1} (with
nothing running, every idle token can be cut and the head fits) holds by~\ref{PP:def-evict}. Step~3 counts the
miss-valued service of a request over its run as $c^m_{k(q)}$, whatever $w_q>0$ is, and bounds that of a request
running at time~0 by $c^m_{k(q)}\omega_q(0)/w_q$: neither uses $w_q\in\{c^h_k,c^m_k\}$. Theorems~\ref{A:LL-Thm2},
\ref{A:LL-Thm3} and Lemmas~\ref{A:LF-Lem4}, \ref{A:LF-Lem5}, \ref{A:LF-Lem8}, \ref{A:LF-Lem9} use no hit decision.
Lemma~\ref{A:LF-Lem10} uses (Sat$^m$-1) and the accounting~\eqref{A:LL-eqWorkInt}. Lemma~\ref{A:LF-Lem11}: turn~1 of
$\iota$ has work $c^m_1$, and in part (b) $\mathcal R=\emptyset$, $D^+=0$ and $s_\iota\le\Emax\le\poolM$, so
Lemma~\ref{PP:hitrule}(a) gives full reuse. The proof of clauses (c) to (e) of Theorem~\ref{A:LF-Thm1} and
App.~\ref{A:sub-A7} use these lemmas as stated. So the lower side holds with full reuse as ``hit'', in either mode.

\emph{The upper side (Apps.~\ref{A:sub-A8}, \ref{A:sub-A10} and~\ref{A:sub-A11}).} In Definition~\ref{A:UI-DefXF} the rule $\phi_{t_0}$
declares $\ell_r=0$ for every follow-up sent after $t_0$ (\ref{PP:def-constr}). Lemma~\ref{A:UI-LemA} is unchanged.
Lemma~\ref{A:UI-LemCpp} holds with $E^\circ_{t_0}$ redefined as the event that every follow-up of $X^F$ sent at a time
$S>t_0$ is in the scope of App.~\ref{A:sub-A3} and has $x_{\min}\lvert\mathrm{Out}^F(S^-)\rvert\ge\poolM$, and with
``reuses nothing'' for ``misses'': if a candidate admission is legal for $X$ it is legal for $X^F$, since the own cached
tokens of a follow-up sent after $t_0$ leave the idle set in both (absorbed in $X$, discarded in $X^F$), so the cut
rule, which reads the same reservations and idle set, makes the same cuts; and at the admission of such an $r$,
Lemma~\ref{PP:cert}(ii) applied to $X$ gives $\ell_r=0$ in $X$, so the discard in $X^F$ is void and both give $r$ the
work $c_{k+1}(0)=c^m_{k+1}$. In Lemma~\ref{A:UI-LemEfminf}, Step~2: the admission of a waiting request sent at a time
$\le t_0$ changes its value from $c^h_k$ to its work, which lies in $[c^h_k,c^m_k]$, so by $\ge0$; a request sent after
$t_0$ gets $c^m_k$ (turn~1 by~\ref{PP:def-work}, a follow-up by the declaration). Steps~3 to~8 do not read the hit
decision. Step~9 proves $x_{\min}\outreq^F(S^-)\ge\poolM$ and $\lvert\mathrm{Out}^F(S^-)\rvert=\outreq^F(S^-)$, which
is $E^\circ_{t_0}$ as defined here (it no longer needs $s_i>0$). So Lemma~\ref{A:UI-LemEfminf} holds with the same
constants, and so does Remark~\ref{A:UI-RemEinf}. Lemma~\ref{A:FM-LemDfm} and the proof of Proposition~\ref{A:UI-St2}
(Step~U1 values turn~1 at $c^m_1$ and a waiting request at $c^h_k\ge c_{\min}$) are unchanged. In the proof of
Corollary~\ref{A:UI-St3}, step~(3), an admission of a request sent at a time $\le t_0$ changes the value by
$w-c^h_k\ge0$, and one of a request sent after $t_0$ has work $c^m_k$ on $\mathcal B_{t_0}$, where it reuses nothing;
Lemma~\ref{A:FM-LemO} uses only $w\ge c_{\min}$. Proposition~\ref{A:UI-St4}, Remark~\ref{A:UI-RemL} and the corollaries
of App.~\ref{A:sub-A11} use these statements as stated.

Every constant is a function of the quantities listed after Theorem~\ref{A:TH1-Thm1} and in
Theorem~\ref{thm:threshold-full}\,(ii)(c), none of which the variant changes. The last sentence of the theorem is
Theorem~\ref{thm:threshold-full}\,(ii)(a) with $\mathcal T$ read as here.
\end{proof}

The theorem answers the question of where the threshold lies when partial matches are allowed, under FCFS admission
and without refresh: at the same place, because the trap empties the pool of everything a follow-up could reuse, and a
partial match needs part of the item to survive. Partial matches can only add service below the threshold, where the
lower side already counts every request at its miss cost. Two readings change: below the threshold ``hit'' means full
reuse, and above it, in keep mode, the trap means zero reuse, a stronger statement than ``no full reuse''.

\begin{lemma}[Until the first miss the two models agree]\label{PP:dom}
Let $X$ be \modelK{} and $Y$ the variant, built from the same driving data, initial state and $U$, with the same
cost values $c^h_k$, $c^m_k$, with a cost function of $Y$ under which a full reuse costs the hit cost
($c_{k+1}(x_{i,k})=c^h_{k+1}$ for every session $i$ and $k\ge1$; the calibrated natural cost meets it), and with a
\emph{cache-blind} server: the time and the request of its candidate admission, and its rates, are measurable functions
of $U$ and of the history read only through the times, kinds, sessions, requests and works of its arrivals, sends,
admissions and completions and the data revealed at them; the eviction events, the hit decisions, the reuses and the
cuts are not read (those of a candidate admission are the ones the rules give). The server (PS) of
App.~\ref{D:LT-sec4} is cache-blind: its rates $1/n_{\rm run}$ read only the set of running requests, its completions
their works, and its admission test $\sum_{\rm running}e+e_{\rm head}\le\poolM$ only reservations, which are revealed
at the arrivals. In either mode, on every locally finite path, up to the admission of the first follow-up that misses in
$X$, the two processes have the same arrivals, sends, admissions and completions at the same times, every follow-up
admitted in $Y$ hits (full reuse), and at every event state each idle item has a cached length in $Y$ at least its
cached length in $X$ (which is 0 or its full size).
\end{lemma}
\begin{proof}
By induction over the non-eviction events. Suppose that after the same non-eviction history both processes have the same
running requests with the same owed works, the same set $\mathcal I$ of idle items (inserted and not yet taken by their
sessions) with the same recencies, and cached lengths $v_n$ in $Y$ and $k_n\in\{0,x_n\}$ in $X$ with $v_n\ge k_n$; this
holds in the initial state. The two histories differ only in what a cache-blind server does not read, so the next
non-eviction event is the same in both. An
arrival, a send or the end of a tool call changes no cached length. A completion inserts the same item with the same
size and recency in both (keep mode, or a non-final turn). Consider an admission of a request with reservation $e$, and
put $R=\sum_{\rm running}e_q+e$, the same in both. If it is a follow-up of $i$ that hits in $X$, then $k_i=x_i$, so
$v_i=x_i$ and it hits in $Y$; both take the item out of $\mathcal I$, and the works are equal: $c^h_{k+1}$ in $X$ by
(C), and $c_{k+1}(x_i)=c^h_{k+1}$ in $Y$ by the hypothesis on the cost. (Without that hypothesis the works can differ,
the cache-blind server then sees different works, and the two paths can split before $X$'s first miss.) (If it misses in
$X$ the induction stops: that admission is the first miss.) Turn~1 has work $c^m_1$ in both. Then $X$ removes whole
items in increasing recency until $\sum_nk'_n\le\poolM-R$; call \emph{kept} the items of $\mathcal I$ with $k'_n=x_n$.
In $X$, if an item $n$ more recent than an item $j$ had $k_n=0$, then $n$ was evicted at an earlier admission at which
$j$, older and in $\mathcal I$, would have been evicted first; so if $k_j=x_j$, every item more recent than $j$ has
$k=x$. Let $j$ be kept, and suppose $Y$ cuts a token of $j$. At that moment every item older than $j$ has cached length 0
in $Y$ (Lemma~\ref{PP:rm}), so the idle total of $Y$ is at most $\sum_{n\succeq j}x_n$, the sum over $j$ and the items
more recent than it. These all have $k_n=x_n$ and are all kept, since $X$ removes in increasing recency and keeps $j$;
so $\sum_{n\succeq j}x_n\le\sum_nk'_n\le\poolM-R$, and (Inv) already holds in $Y$, so $Y$ makes no cut: a contradiction.
So $v'_j=x_j=k'_j$ for every kept $j$, and $v'_n\ge0=k'_n$ for the others. The hypothesis holds after the admission.
\end{proof}
So, for a cache-blind server and a cost under which a full reuse costs the hit cost, the admission of the first
follow-up of $Y$ without full reuse is, path by path, never earlier than $\tau_{\rm miss}$ of $X$ (App.~\ref{app:life}).
In the setting of App.~\ref{D:LT-sec4}, which includes (PS) and costs by turn index, every bound on
$P(\tau_{\rm miss}\le t)$ and on $E[\tau_{\rm miss}]$ in Theorem~\ref{D:LT-ThmL2} is therefore a bound of the same form
for that time in the variant, from the same initial states.

\paragraph{A prefix shared by all sessions.}
\begin{definition}[A shared prefix]\label{PP:sp-def}
Fix $p\ge0$. As Definition~\ref{A:modelK} or~\ref{PP:def}, except: a block of $p$ tokens opens the context of every
request; reservations and items are $e_q=p+e'_q$ and $x_q=p+x'_q$, where the private sizes $(e',x')$ obey (H1), (H2)
with $0<e'_{\min}$ and $E'_{\max}\le\poolM-p$; the pool stores the block once, so (Inv) reads
$p\,\mathbf 1\{\text{block resident}\}+\sum_{\rm running}e'_q+\sum_{\rm idle}(\text{private cached length})\le\poolM$,
and FCFS legality reads $p+\sum_{\rm running}e'_q+e'_{\rm head}\le\poolM$; the block is resident in the initial state,
and it is cut only when no private token is idle (it is the parent of every item, the rule of a tree that frees leaves
only); a follow-up reuses its private item as in~\ref{PP:def-reuse}, with private costs $c'_k(\ell')\in[c'^h_k,c'^m_k]$,
$c'_k(0)=c'^m_k$, and turn~1 has work $c'^m_1$ (only its private part is computed).
\end{definition}

\begin{proposition}[A shared prefix moves the threshold to its own all-miss capacity]\label{PP:sp}
In the model of Definition~\ref{PP:sp-def} the block is never cut. The process is, event by event, \modelK{} (resp.\
the variant) with the pool $\poolM'=\poolM-p$, the sizes $(e',x')$ and the costs $c'$. Hence
Theorem~\ref{thm:threshold-full} (resp.\ Theorem~\ref{PP:thm}) holds with
\[\lambda'_{\rm miss}=\Big(\sum_kG_kc'^m_k\Big)^{-1},\qquad W'_{\max}=\sum_{k\le K}c'^m_k,\]
the load $\lambda/\lambda'_{\rm miss}$ in place of $\rhoK$, $\poolM'$, $x'_{\min}$,
$R'_{\max}=\lfloor\poolM'/e'_{\min}\rfloor$, and $\mustar$ read for the miss-valued rate at the private miss costs: the
threshold is $\mustar\lambda'_{\rm miss}$.
\end{proposition}
\begin{proof}
A cut is made only while (Inv) fails with the new reservation added. If no private token is idle, the left side of
(Inv) is $p+\sum_{\rm running}e'_q+e'_{\rm new}\le\poolM$ by the legality of the admission, so (Inv) holds and no cut is
made; by the rule of Definition~\ref{PP:sp-def} the block is therefore never cut, and it is resident at every event
state. Remove it from the state: (Inv) and legality become those of \modelK{} with the pool $\poolM-p$ and the private
sizes, which obey (H1), (H2) with $E'_{\max}\le\poolM'$; the hit rule, the reuse, the cuts and the works are those of
\modelK{} (resp.\ the variant) on the private items, with the costs $c'$, which obey (C) (resp.\ (C$_{\rm pp}$)) and
$c'^h_1=c'^m_1$. The arrival, tool-call and server parts are unchanged. So the two processes have the same events, and
the theorems apply with the primed quantities.
\end{proof}
The proposition is a relabelling, and its content is which capacity is the threshold: the all-miss capacity with the
prefix cached, $\lambda'_{\rm miss}$, not the capacity with the cache off, in which every turn computes the prefix
again. In the trap the private parts miss and the prefix stays cached, so a trapped server is not a cache-off server. In
the shared-prefix cell of App.~\ref{appK:sp}, $\lambda'_{\rm miss}$ is the model counterpart of $\hat\lambda_{\rm trap}$,
not of $\hat\lambda_{\rm off}$. The cell does not test this: it enables SGLang's refresh of the matched prefixes of
waiting requests, its $\mustar$ is not measured, and its decode lengths are random per request, all outside the model
(Remark~\ref{PP:rem-std}).

\begin{remark}[What is standard, and what is not covered]\label{PP:rem-std}
LRU over tokens or blocks, with the blocks of a context freed tail first, is a stack algorithm, and
Lemma~\ref{PP:hitrule} is the inclusion property of \citet{mattson1970evaluation} read at that granularity, as
Lemma~\ref{A:ST-A1} is at the granularity of items; the transfer of App.~\ref{app:model} is routine once the hit rule
and the certificate are restated. New here are the zero-reuse certificate (Lemma~\ref{PP:cert}(ii)), which the trap
needs, the statement that partial reuse leaves the threshold where it is, and the agreement up to the first miss
(Lemma~\ref{PP:dom}). Not covered:
\begin{itemize}[leftmargin=*, itemsep=1pt]
\item any admission order other than send order, in particular longest-prefix-match (LPM) admission, which reorders the
waiting requests by match length: Step~1 of the hit rule (FCFS without skipping) fails under it;
\item a refresh of the recency of idle items, such as SGLang's refresh of the matched prefixes of waiting requests,
which the recorded SGLang cells enable and which \modelK{} also excludes (App.~\ref{A:sub-A3});
\item eviction rules that are not in recency order (Remark~\ref{PP:rem-rm}); whether they move the threshold is open;
\item free mode above the threshold in the variant; for \modelK{}, (ii)(a) and (b) are proved if $G_2>0$ by the
waiting-set argument of App.~\ref{FM:sec}, which would need the same step here;
\item Theorem~\ref{thm:cap} in the variant, which is argued, not checked (Table~\ref{PP:tab});
\item reuse of another session's private tokens other than a prefix common to all; a shared prefix that is not cached at
time~0 (the cold start of a run, when the first requests compute it); preemption; and costs that are random per
request, such as costs of sampled decode lengths.
\end{itemize}
That the engines' eviction is in recency order with the blocks of a context freed tail first is a reading of their
documented designs, not checked against their code here.
\end{remark}

\subsection{Preemption extensions: auxiliary proofs}\label{PE:S-sec}
This section completes App.~\ref{PE:sec} above.
The model is the model with preemption of that sub-section, in keep mode,
under (K$_{\rm fm}$). Two sets of rules are treated together. \emph{Case \textup{(Ahead)}}: the position rule
\textup{(Ahead)} with the work rule \textup{(Owe)}; we put $\bar I=0$. \emph{General case}: any position
rule with the work rule \textup{(Owe$^+$)} of App.~\ref{PE:model}, with its constant $\underline y$; we put
$\bar I=\lfloor\poolM/\underline y\rfloor$, and $\bar I=0$ if $\underline y=\infty$; by (Inv),
in every event state at most $\bar I$ sessions hold an idle item of size at least $\underline y$. In both
cases, under (Hi), the number $C[a,a']$ of the requests that complete at times in $[a,a']$
satisfies, for all $0\le a\le a'$,
\begin{equation}\label{PE:S-win}
C[a,a']\ \le\ R_{\max}+\bar I+\frac{\muhi(a'-a)}{c_{\min}}:
\end{equation}
in case \textup{(Ahead)} this is Step~2 of the proof of Theorem~\ref{PE:thm-up}, and in the general case it is
Lemma~\ref{PE:S-lem-win} below. We write $b_C=R_{\max}+\bar I+\muhi/c_{\min}$.

\subsubsection{The tools for the construction with preemption}\label{PE:S-tools}
The process $X$ is built from the driving data $\xi$ and from $U$ by the construction of item~\ref{A:modelK-con}
of Definition~\ref{A:modelK}: after the $n$-th event the next event is the first, in the fixed order, of the
server's candidate (an admission or a preemption), the candidate completions (the first times at which the service
of a running request reaches the work of its run), the next arrival and the next end of a tool call in progress.
For another data point $\xi'$ we write $X[\xi']$ for the process built by the same rule from $\xi'$ and $U$; it is
defined for every $\xi'$ with finitely many arrivals in bounded time and with tool times in $[0,\infty]$ (a tool
call of length $+\infty$ never ends), because the rule is defined and legal on every history, and
Lemma~\ref{PE:lem-order}\,\ref{PE:lo-fin} holds for it.

\begin{lemma}[Changing the data; Lemmas~\ref{A:ST-N}, \ref{A:T1-PathMeas} and~\ref{A:FM-LemS} with
preemption]\label{PE:S-lem-data}
For the construction with preemption:
\begin{enumerate}[label=(\alph*), ref=(\alph*), leftmargin=*, itemsep=1pt]
\item The path of $X$ (the sequence of its events, with their times and the data they reveal) is a measurable
function of $(\xi,U)$.
\item Let $t\ge0$ and let $\xi^{(t)}$ be $\xi$ with every arrival after $t$ deleted. Then $X[\xi]$ and
$X[\xi^{(t)}]$ have the same events at times $\le t$, with the same revealed data.
\item Let $\Gamma\subset\mathcal C$ be finite and let $\xi^\Gamma$ be $\xi$ with $Z_c$ replaced by $+\infty$ for
$c\in\Gamma$. If none of the first $m$ events of $X[\xi]$ is the end of a tool call of $\Gamma$, then the first $m$
events of $X[\xi]$ and of $X[\xi^\Gamma]$ coincide, with the same revealed data.
\item For $c\in\mathcal C\setminus\mathcal C_0$ the start $L_c$ is the same in $X[\xi]$ and in $X[\xi^{\{c\}}]$; so
$L_c$ is a measurable function of $U$ and of the driving data other than $Z_c$.
\end{enumerate}
\end{lemma}
\begin{proof}
(a) The $(n+1)$-th event is a measurable function of the history $\mathcal E_n$, of $U$ and of the data: the
candidate and the rates by the rule; a candidate completion as the first time at which the integral of a rate
reaches the owed work; the next arrival and the next end of a tool call as functions of the data and of
$\mathcal E_n$; and the first of these in the fixed order is a measurable choice. The path is a countable
composition of such maps.

(b), (c) By induction. Suppose that the first $n$ events of the two processes coincide, with the same data. Then
they have the same history, so the same candidate, the same rates and the same candidate completions; the other
objects that compete for the next event are the same, except that $X[\xi^{(t)}]$ lacks the arrivals after $t$,
resp.\ that the ends of the tool calls of $\Gamma$ are at $+\infty$ in $X[\xi^\Gamma]$. In (b): if the $(n+1)$-th
event of $X[\xi]$ is at a time $\le t$, it is not a deleted arrival and it is the first of the objects of $X[\xi]$,
so it is the first of the objects of $X[\xi^{(t)}]$, a subset that contains it; if it is at a time $>t$, every
object of both processes is at a time $>t$ and neither has a further event at a time $\le t$. In (c): if the
$(n+1)$-th event of $X[\xi]$ is not the end of a tool call of $\Gamma$, it is the first among objects that
$X[\xi^\Gamma]$ has at the same times, and the other objects of $X[\xi^\Gamma]$ are at $+\infty$.

(d) The end of $c$, the send of the next turn, comes after its start, the completion of its turn. If $c$ starts at
the $m$-th event of $X[\xi]$, none of the first $m$ events is the end of $c$, and by (c) the first $m$ events of
$X[\xi^{\{c\}}]$ are the same. If $c$ never starts in $X[\xi]$, no event is its end, all events coincide, and $c$
never starts in $X[\xi^{\{c\}}]$. Measurability: (a), and $\xi^{\{c\}}$ does not contain $Z_c$.
\end{proof}

For $\theta\ge0$ let $\nu_\theta$ be the law of $Z-\theta$ given $Z>\theta$ ($\delta_0$ if $P(Z>\theta)=0$). The
residual $R_c(t)$ of a tool call is that of App.~\ref{A:sec-model}.

\begin{lemma}[The conditional law at a deterministic time; Lemma~\ref{A:LF-Lem6}\,(a) with
preemption]\label{PE:S-lem-cond}
Fix $t\ge0$, a finite set $\Gamma\subset\mathcal C\setminus\mathcal C_0$, Borel functions
$g_c:[0,\infty)\to[0,1]$, $c\in\Gamma$, a bounded measurable function $f$ of a marked configuration, and
$\mathcal E\in\mathcal F_t$. Let $O=\bigcap_{c\in\Gamma}\{\Gamma_c>t\}$. Then $O\in\mathcal F_t$ and
\begin{multline}\label{PE:S-cond}
E\Big[\mathbf 1_{\mathcal E}\mathbf 1_O\prod_{c\in\Gamma}g_c\big(R_c(t)\big)f(\Pi_t)\Big]\\
=E\Big[\mathbf 1_{\mathcal E}\mathbf 1_O\prod_{c\in\Gamma}\kappa_c\Big]E[f(\Pi)],
\end{multline}
where $\kappa_c=\nu_{t-L_c}(g_c)$ on $\{L_c\le t<\Gamma_c\}$ and $\kappa_c=E[g_c(Z)]$ on $\{L_c>t\}$ (the
$\kappa_c$ of Lemma~\ref{A:LF-Lem6}; not the number $\kappa$ of preemptions of Theorem~\ref{PE:thm-low}). In
particular:
\begin{enumerate}[label=(\alph*), ref=(\alph*), leftmargin=*, itemsep=1pt]
\item\label{PE:S-cond-a} $\Pi_t$ is independent of $\mathcal F_t$ and has the law of $\Pi$;
\item\label{PE:S-cond-b} for $c\in\mathcal C\setminus\mathcal C_0$ and a Borel set $B$:
$P(\mathcal E\cap\{L_c>t\}\cap\{Z_c\in B\})=P_Z(B)\,P(\mathcal E\cap\{L_c>t\})$;
\item\label{PE:S-cond-c} under \textup{(K)}, for $y\ge0$:
$E[\mathbf 1_{\mathcal E}\mathbf 1_O\prod_{c\in\Gamma}\mathbf 1\{R_c(t)<y\}f(\Pi_t)]
=(1-e^{-y/\bar z})^{|\Gamma|}P(\mathcal E\cap O)\,E[f(\Pi)]$.
\end{enumerate}
\end{lemma}
\begin{proof}
Whether a tool call $c\notin\mathcal C_0$ has started, and has ended, by $t$ is read from the path up to $t$ (its
start is a completion and its end a send), and so is $L_c$ on $\{L_c\le t\}$; so $O$, the events $\{L_c>t\}$ and the
$\kappa_c$ are $\mathcal F_t$-measurable. We work on locally finite paths; $(\mathcal F_t)$ is completed.

\emph{Step 1 (freezing).} Let $X''=X[(\xi^{(t)})^\Gamma]$: the arrivals after $t$ are deleted and the tool calls of
$\Gamma$ never end. Let $L''_c$ be the start of $c$ in $X''$, $\varepsilon_c=\mathbf 1\{L''_c\le t\}$,
$\theta_c=(t-L''_c)^+$, and $O''=\bigcap_{c\in\Gamma}(\{\varepsilon_c=0\}\cup\{Z_c>\theta_c\})$. \emph{On $O\cup O''$
the processes $X$ and $X''$ have the same events at times $\le t$, and $O=O''$.} Indeed, by
Lemma~\ref{PE:S-lem-data}\,(b), $X$ and $X^{(t)}=X[\xi^{(t)}]$ have the same events at times $\le t$. If none of
these is the end of a tool call of $\Gamma$, then by Lemma~\ref{PE:S-lem-data}\,(c) they are the first events of
$X''$, and the next event of $X''$ is at a time $>t$, because its objects at that step are objects of $X^{(t)}$, all
at times $>t$, or are at $+\infty$. This hypothesis holds on $O$. It holds on $O''$: otherwise take the first event
of $X^{(t)}$, at a time $\le t$, that is the end of some $c\in\Gamma$; before it the processes agree, so $c$ started
at the same event in both, $L''_c\le t$, and it ends at $L''_c+Z_c\le t$, that is $Z_c\le\theta_c$ with
$\varepsilon_c=1$. So on $O\cup O''$ the events at times $\le t$ agree, hence $\{L_c\le t\}=\{L''_c\le t\}$ and
$L_c=L''_c$ there. On $O$, if $\varepsilon_c=1$ then $Z_c=\Gamma_c-L_c>\theta_c$: $O\subseteq O''$. On $O''$, if
$L_c\le t$ then $\varepsilon_c=1$ and $\Gamma_c=L''_c+Z_c>t$, and if $L_c>t$ then $\Gamma_c>t$: $O''\subseteq O$.
On $O$, therefore, $R_c(t)=Z_c-\theta_c$ if $\varepsilon_c=1$ and $R_c(t)=Z_c$ if $\varepsilon_c=0$; $c$ is in
progress at $t$ if and only if $\varepsilon_c=1$, and then $t-L_c=\theta_c$.

\emph{Step 2 (what the frozen path depends on).} Fix $\ell\ge0$. Let $\mathcal K_\ell$ be generated by the Poisson
epochs in $[0,t]$; $T_1,\dots,T_\ell$ and the burst and initial turn counts; all size vectors; $U$; and the
$Z_{c'}$, $c'\notin\Gamma$. Then $\{N(t)=\ell\}\in\mathcal K_\ell$, and on $\{N(t)=\ell\}$ the data
$(\xi^{(t)})^\Gamma$ are $\mathcal K_\ell$-measurable: its fresh sessions are those with the labels $1,\dots,\ell$,
and its tool times are the $Z_{c'}$, $c'\notin\Gamma$, and $+\infty$. By Lemma~\ref{PE:S-lem-data}\,(a) the path of
$X''$, and so $(\varepsilon_c,\theta_c)_{c\in\Gamma}$, coincide on $\{N(t)=\ell\}$ with $\mathcal K_\ell$-measurable
random elements. Let $\mathfrak G_\ell$ be generated by the Poisson epochs in $(t,\infty)$ and
$T_{\ell+1},T_{\ell+2},\dots$. The $\sigma$-algebras $\mathcal K_\ell$, $\sigma(Z_c,c\in\Gamma)$ and
$\mathfrak G_\ell$ are independent: they use disjoint coordinates of the five independent families of (P5), the
Poisson epochs in $[0,t]$ and in $(t,\infty)$ are independent, the fresh turn counts are i.i.d., and the $Z_c$,
$c\notin\mathcal C_0$, are i.i.d.\ $P_Z$ and independent of the initial residuals. The configuration $\Pi^{(\ell)}$
of the epochs after $t$, shifted by $-t$ and marked by $T_{\ell+1},T_{\ell+2},\dots$, is
$\mathfrak G_\ell$-measurable and has the law of $\Pi$; on $\{N(t)=\ell\}$, $\Pi_t=\Pi^{(\ell)}$.

\emph{Step 3 (reduction of $\mathcal E$).} The class of the events $\mathcal E'$ for which some
$\mathcal D'\in\mathcal K_\ell$ has $P((\mathcal E'\triangle\mathcal D')\cap O\cap\{N(t)=\ell\})=0$ is a
$\sigma$-algebra that contains the null sets. It contains the generators of $\mathcal F_t$: each is $\{W\in D\}$
for a random element $W$ (an epoch $\le t$, a turn count or a size vector of a session arrived by $t$, $U$, the path
of $X$ up to $t$) that on $O\cap\{N(t)=\ell\}$ equals a $\mathcal K_\ell$-measurable one (Step~2, and Step~1 for the
path). So there is $\mathcal D\in\mathcal K_\ell$, $\mathcal D\subseteq\{N(t)=\ell\}$, with
$\mathbf 1_{\mathcal E}\mathbf 1_O\mathbf 1\{N(t)=\ell\}=\mathbf 1_{\mathcal D}\mathbf 1_O$ almost surely.

\emph{Step 4 (computation).} Put
$h_c=\varepsilon_c\mathbf 1\{Z_c>\theta_c\}g_c(Z_c-\theta_c)+(1-\varepsilon_c)g_c(Z_c)$ and
$\eta_c=\varepsilon_c\mathbf 1\{Z_c>\theta_c\}\nu_{\theta_c}(g_c)+(1-\varepsilon_c)E[g_c(Z)]$; both vanish off
$\{\varepsilon_c=0\}\cup\{Z_c>\theta_c\}$. By Steps 1 to 3, almost surely,
with $\mathbf 1_\ell=\mathbf 1\{N(t)=\ell\}$,
\begin{align*}
\mathbf 1_{\mathcal E}\mathbf 1_O\mathbf 1_\ell\prod_cg_c(R_c(t))\,f(\Pi_t)
&=\mathbf 1_{\mathcal D}\prod_ch_c\,f(\Pi^{(\ell)}),\\
\mathbf 1_{\mathcal E}\mathbf 1_O\mathbf 1_\ell\prod_c\kappa_c&=\mathbf 1_{\mathcal D}\prod_c\eta_c.
\end{align*}
By the independence of Step~2 and Fubini, integrating out $(Z_c)_{c\in\Gamma}$ and $\Pi^{(\ell)}$, and using
$E[\mathbf 1\{Z>\theta\}g(Z-\theta)]=\bar G_>(\theta)\nu_\theta(g)$, both
$E[\mathbf 1_{\mathcal D}\prod_ch_cf(\Pi^{(\ell)})]$ and $E[\mathbf 1_{\mathcal D}\prod_c\eta_c]E[f(\Pi)]$ equal
\begin{multline*}
E\Big[\mathbf 1_{\mathcal D}\prod_{c\in\Gamma}\big(\varepsilon_c\bar G_>(\theta_c)\nu_{\theta_c}(g_c)\\
+(1-\varepsilon_c)E[g_c(Z)]\big)\Big]\,E[f(\Pi)].
\end{multline*}
Summing over $\ell$ gives~\eqref{PE:S-cond}.

\ref{PE:S-cond-a} is the case $\Gamma=\emptyset$. \ref{PE:S-cond-b}: take $\Gamma=\{c\}$, $g_c=\mathbf 1_B$, $f=1$
and the event $\mathcal E\cap\{L_c>t\}\in\mathcal F_t$; it is contained in $O$, and on it $R_c(t)=Z_c$ and
$\kappa_c=P_Z(B)$. \ref{PE:S-cond-c}: under (K), $\nu_\theta$ is the exponential law of mean $\bar z$ for every
$\theta$, so with $g_c=\mathbf 1_{[0,y)}$ every $\kappa_c$ equals $1-e^{-y/\bar z}$ on $O$.
\end{proof}
Equation~\eqref{PE:S-cond} is~\eqref{A:LF-61} of Lemma~\ref{A:LF-Lem6}\,(a) for the construction with preemption:
the product over the tool calls that have not ended, with $\kappa_c=0$ for one that has. Steps 4 and~5 of the proof
of Theorem~\ref{PE:thm-up} use \ref{PE:S-cond-a} and \ref{PE:S-cond-b}; Sub-section~\ref{PE:S-empty} uses
\ref{PE:S-cond-c}.

\begin{lemma}[Sessions in tool calls; Lemmas~\ref{A:FM-LemDfm} and~\ref{A:FM-LemO} with
preemption]\label{PE:S-lem-tool}
Assume \textup{(K$_{\rm fm}$)} and \textup{(Hi)}, in one of the two cases of this section.
\begin{enumerate}[label=(\alph*), ref=(\alph*), leftmargin=*, itemsep=1pt]
\item For every $u\ge0$, $E[n_{\rm tool}(u)]\le C_Y:=n_{\rm tool}(0)+b_C(1+\bar z)$. Hence
$\liminf_{m\to\infty}n_{\rm tool}(m)<\infty$ almost surely, along the integers.
\item Almost surely, the largest number of sessions in a tool call in an event state current at $t$, divided by
$t$, tends to 0 as $t\to\infty$; in particular $n_{\rm tool}(t)/t\to0$.
\end{enumerate}
\end{lemma}
\begin{proof}
(a) By Lemma~\ref{A:LL-FactTC}, $n_{\rm tool}(u)\le n_{\rm tool}(0)+\sum_{c\notin\mathcal C_0}\mathbf 1\{L_c\le
u<L_c+Z_c\}$. For $c\notin\mathcal C_0$, $L_c$ is a function of data independent of $Z_c$
(Lemma~\ref{PE:S-lem-data}\,(d), (P5)), so $P(L_c\le u<L_c+Z_c)=E[\mathbf 1\{L_c\le u\}\bar G_>(u-L_c)]$ by Fubini.
On every path, cover $[0,u]$ by the windows $[u-i-1,u-i]\cap[0,\infty)$, $i=0,\dots,\lfloor u\rfloor$, of length at
most~1. By~\eqref{PE:S-win} at most $b_C$ indices $c$ have $L_c$ in the $i$-th window, and for them
$\bar G_>(u-L_c)\le\bar G_>(i)$. So $\sum_{c\notin\mathcal C_0:\,L_c\le u}\bar G_>(u-L_c)\le
b_C\sum_{i\ge0}\bar G_>(i)\le b_C(1+\bar z)$ (Lemma~\ref{A:FM-Eq01}). By Fatou's lemma
$E[\liminf_mn_{\rm tool}(m)]\le C_Y$.

(b) Let $\zeta(n)=\max_{m\le n,\,k\le K}Z_{m,k}$ over the fresh labels. For $\epsilon>0$,
$\sum_mP(\max_kZ_{m,k}>\epsilon m)\le K\sum_m\bar G_>(\epsilon m)\le K\bar z/\epsilon<\infty$, so by the first
Borel-Cantelli lemma $\limsup_n\zeta(n)/n\le\epsilon$ almost surely, for every rational $\epsilon$; with
$N(t)/t\to\lambda$, $\zeta(N(t))/t\to0$ almost surely. In an event state current at $t$ the sessions in a tool call
are initial or burst sessions, at most $n(0)+B$, or fresh sessions $m\le N(t)$ in a tool call $c=(m,k)$ with
$L_c\le t\le L_c+Z_c$, so with $L_c\in[t-h,t]\cap[0,\infty)$, $h=\zeta(N(t))$; by~\eqref{PE:S-win} there are at
most $R_{\max}+\bar I+\muhi h/c_{\min}$ of these.
\end{proof}

\subsubsection{Every position rule: proof of Proposition~\ref{PE:prop-back}\,\ref{PE:back-b}}\label{PE:S-back}
In this sub-section the rules are those of the general case: any position rule, any victim, any item left,
\textup{(Run-$\varsigma$)} and \textup{(Owe$^+$)}; $\bar I=\lfloor\poolM/\underline y\rfloor$.

\begin{lemma}[Works, completions in a window and the valuation under \textup{(Owe$^+$)}]\label{PE:S-lem-win}
Under the rules of this sub-section, on every locally finite path:
\begin{enumerate}[label=(\alph*), ref=(\alph*), leftmargin=*, itemsep=1pt]
\item\label{PE:S-win-a} If the work of run $l$ of a request is at least $c_{\min}$, in particular if run $l$ is its
first run or is not admitted with an item of size at least $\underline y$, and the request completes in run
$m\ge l$, then it receives at least $c_{\min}$ in the runs $l,\dots,m$.
\item\label{PE:S-win-b} Under \textup{(Hi)}, for $0\le a\le a'$, at most
$R_{\max}+\bar I+\muhi(a'-a)/c_{\min}$ requests complete at times in $[a,a']$.
\item\label{PE:S-win-c} Take the valuation of Step~3 of the proof of Theorem~\ref{PE:thm-up}, except that a
request that waits after a preemption is valued at $w-\omega$ if its session holds an idle item of size at least
$\underline y$, and at $\max(c_{\min},w-\omega)$ otherwise. Then~\eqref{PE:val} of the paper holds, the state after the $n$-th
event has at least $V_n/\Wmax$ present sessions, and in every event state every present session that does not run
is worth at least $c_{\min}$, except at most $\bar I$ of them.
\end{enumerate}
\end{lemma}
\begin{proof}
\ref{PE:S-win-a} By \textup{(Owe)}, as in Step~1, $w_m\ge w_l-\sum_{l\le l'<m}\omega_{l'}$; at the completion
$\omega_m=w_m$, so $\sum_{l\le l'\le m}\omega_{l'}\ge w_l\ge c_{\min}$. The two cases named are (C) and the second
half of \textup{(Owe$^+$)}.

\ref{PE:S-win-b} Let $\Sigma_a$ be the event state after the last event before the time $a$. A request that
completes in $[a,a']$ is of one of three kinds. (1) It runs in $\Sigma_a$: at most $R_{\max}$ requests. (2) It waits
in $\Sigma_a$ after a preemption and its session holds there an idle item of size at least $\underline y$: at most
$\bar I$ requests, by (Inv). (3) Neither. Then its first run admitted at a time $\ge a$ has work at least
$c_{\min}$: by (C) if it is the first run of the request; otherwise the request waits in $\Sigma_a$ after a
preemption, its session holds no idle item of size at least $\underline y$ in $\Sigma_a$, and none enters the pool
while the request waits (an item of a session enters only at a completion or a preemption of one of its requests),
so the run is not admitted with such an item. By \ref{PE:S-win-a} the request receives at least $c_{\min}$ from that
run to its completion, all of it during $[a,a']$, in which at most $\muhi(a'-a)$ is delivered.

\ref{PE:S-win-c} As in Step~3, with these events read differently. A preemption replaces the owed work $w-\omega$
by $w-\omega$ or by $\max(c_{\min},w-\omega)$. A later admission with an item of size at least $\underline y$
replaces $w-\omega$ by $w'\ge w-\omega$; another later admission replaces $\max(c_{\min},w-\omega)$ by
$w'\ge\max(c_{\min},w-\omega)$, by \textup{(Owe$^+$)}. An eviction changes nothing, or, if it removes an item of
size at least $\underline y$ of a session whose request waits after a preemption, replaces $w-\omega$ by
$\max(c_{\min},w-\omega)$. So only a late hit lowers the value, by at most $\Delta$. A present session that does not
run is in a tool call, or its request waits and is worth $c^h_k$, $c^m_k$ or $\max(c_{\min},w-\omega)$, all at
least $c_{\min}$, or $w-\omega$ in the excepted case, which concerns at most $\bar I$ sessions.
\end{proof}

\begin{proposition}[Every position rule]\label{PE:S-prop-gen}
Assume the rules of this sub-section, \textup{(K$_{\rm fm}$)}, \textup{(R)}, \textup{(Hi)}, \textup{(U$_\infty$)}
with $b'$ and $\muinf$, and $\rhoK>\muinf$. Fix $\rho'\in(\muinf,\rhoK)$ and put $N_c=\poolM/x_{\min}$;
$\tau=2\Delta N_c/(\rho'-\muinf)$ if $\Delta>0$ and $\tau=1$ if $\Delta=0$;
$\varepsilon_h=\Delta N_c/\tau\le(\rho'-\muinf)/2$; $b''=\max\big(b',N_c+R_{\max}(1+\tau/\varsigma)\big)$;
\[\eta=\frac1{\muhi}\min\Big\{\frac{c_{\min}^2}{2\Wmax},\ \frac{(\rho'-\muinf-\varepsilon_h)c_{\min}}
{2\lambda\Wmax}\Big\};\]
$\Lambda(t_0)$ as in clause (ii)(c), with this $\eta$ and the valuation of
Lemma~\ref{PE:S-lem-win}\,\ref{PE:S-win-c}; and
$v_\delta=b''+C_G/\Wmax+R_{\max}+\bar I+\muhi(\eta C_H+a_\delta)/c_{\min}$, with $C_G$, $C_H$ and
$a_\delta$ as in clause (ii)(c) for this $\eta$. Then:
\begin{enumerate}[label=(\alph*), ref=(\alph*), leftmargin=*, itemsep=1pt]
\item\label{PE:S-gen-a} for every deterministic $t_0>t_B$ and $\delta\in(0,1)$, almost surely on
$\{\Lambda(t_0)\ge v_\delta\}\cap\{\sigma_0<t_0\}$, with conditional probability at least $1-\delta$ given
$\mathcal F_{t_0}$: $\outreq(t)\ge b'$ for every $t\ge t_0$, and at most $N_c(t-t_0)/\tau$ follow-ups sent after
$t_0$ are admitted with their item at their first admission by the time $t$, for every $t\ge t_0$;
\item\label{PE:S-gen-b} almost surely $\liminf_t\outreq(t)/t\ge(\rhoK-\muinf)/\Wmax$, and the same for $n(t)/t$ and
for the number of sessions with a waiting request divided by $t$;
\item\label{PE:S-gen-c} almost surely
$\limsup_t\mathrm{Hits}(t)/\log t\le N_c/\log\big(1+\varsigma(\rhoK-\muinf)/(R_{\max}\Wmax)\big)$.
\end{enumerate}
Under \textup{(S$_*$)} and $\lambda>\mustar\lmiss$, \ref{PE:S-gen-b} and \ref{PE:S-gen-c} hold with $\mustar$ in
place of $\muinf$: this is Proposition~\ref{PE:prop-back}\,\ref{PE:back-b}.
\end{proposition}
\begin{proof}
$\mathcal B^\circ_{t_0}$ is the event of Step~4 of the proof of Theorem~\ref{PE:thm-up}, with the present $b''$.

\emph{Step A (late hits).} Let $n>n_0$, and suppose that $\sigma_0<t_0$ and that the states after the events
$n_0,\dots,n-1$ have at least $b''$ outstanding requests. Let $r$ be a late hit among the events $n_0+1,\dots,n$,
sent at $S$ and admitted at $A$. As in (4a), $|\mathrm{Out}(S^-)|\ge b''$. By
Lemma~\ref{PE:lem-order}\,\ref{PE:lo-wait} and $s_i\ge x_{\min}$,
\begin{multline*}
A-S\ \ge\ \varsigma\Big(\frac{b''-N_c+1}{R_{\max}}-1\Big)\\
\ge\ \varsigma\Big(1+\frac\tau\varsigma+\frac1{R_{\max}}-1\Big)>\tau.
\end{multline*}
So no late hit is admitted before $t_0+\tau$. For an integer $j\ge1$ let $u=t_0+j\tau$. A late hit admitted at a
time $A\in[u,u+\tau)$ was sent at $S<A-\tau<u$. In the event state after the last event before $u$ it waits, has
never been admitted, and its item, which is resident from the completion of its previous turn to $A$, is resident.
Each of these follow-ups holds the item of its previous turn, of size at least $x_{\min}$ (H2), and a session holds
at most one idle item; by (Inv) there are at most $N_c$ of them. Hence $H_n\le N_c(t_n-t_0)/\tau$ and
$\Delta H_n\le\varepsilon_h(t_n-t_0)$.

\emph{Step B (a deep backlog persists).} Steps (4b) and (4c) hold with three changes: $\Delta H_n\le\varepsilon_hs$
by Step~A, in place of $H_n=0$, so the state has at least
$(V(t_0)-C_G+(\rho'-\muinf-\varepsilon_h)s)/\Wmax$ present sessions;
Lemma~\ref{PE:S-lem-win}\,\ref{PE:S-win-b} in place of Step~2, so at most
$R_{\max}+\bar I+\muhi h/c_{\min}$ tool calls; and the coefficient of $s$ is
$(\rho'-\muinf-\varepsilon_h)/\Wmax-2\lambda\muhi\eta/c_{\min}\ge0$, by the choice of $\eta$. So, almost surely on
$\{\Lambda(t_0)\ge v_\delta\}\cap\{\sigma_0<t_0\}$, $P(\mathcal B^\circ_{t_0}\mid\mathcal F_{t_0})\ge1-\delta$. On
$\mathcal B^\circ_{t_0}$, $\outreq(t)\ge b''\ge b'$ for every $t\ge t_0$, and Step~A bounds the late hits. This is
\ref{PE:S-gen-a}.

\emph{Step C (a deep state is reached).} Step~5 holds with $R_{\max}+\bar I$ in place of $R_{\max}$ in
$b_C$ and in $C_1$: of the sessions present at $m$ that do not leave in the window, at most $R_{\max}$ run at $m+1$,
and every other one is worth at least $c_{\min}$ except at most $\bar I$ of them
(Lemma~\ref{PE:S-lem-win}\,\ref{PE:S-win-c}). With Lemma~\ref{PE:S-lem-tool}\,(a),
$P(\bigcup_m\mathcal B^\circ_m)=1$.

\emph{Step D (growth).} Fix an integer $t_0>t_B$ and work on $\mathcal B^\circ_{t_0}$. Let $t>t_0$ and consider an
event state current at $t$, the state after the $n$-th event, $n\ge n_0$, $t_n\le t\le t_{n+1}$. Since
$\sigma\le\muinf$ on $[t_0,t_n)$, Lemma~\ref{PE:S-lem-win}\,\ref{PE:S-win-c} gives, if $n>n_0$, at least
$(V(t_0)+A^m(t_0,t_n)-\muinf(t_n-t_0)-\Delta H_n)/\Wmax$ present sessions; for $n=n_0$ the state is $X(t_0)$, with at
least $V(t_0)/\Wmax$ sessions. No event lies in $(t_n,t_{n+1})$, so the arrivals in $[t_n,t]$, and for $n=n_0$ those
in $(t_0,t]$, are at the times $t_n$ or $t$: at most two, almost surely, each of work at most $\Wmax$. With $H(t)$ the
number of late hits at times $\le t$, the state has, in both cases, at least
$(V(t_0)+A^m(t_0,t]-\muinf(t-t_0)-\Delta H(t))/\Wmax-2$ present sessions. By the strong law,
$A^m(t_0,t]/t\to\rhoK$; by Lemma~\ref{PE:S-lem-tool}\,(b) the sessions in a tool call in such a state are $o(t)$.
Let $g(t)$ be the smallest number of outstanding requests of an event state current at $t$. Then, almost surely on
$\mathcal B^\circ_{t_0}$,
\begin{equation}\label{PE:S-growth}
\liminf_{t\to\infty}\frac{g(t)}t\ \ge\ \frac1{\Wmax}\Big(\rhoK-\muinf-\Delta\limsup_{t\to\infty}\frac{H(t)}t\Big),
\end{equation}
and by Step~A the right side is at least $(\rhoK-\muinf-\varepsilon_h)/\Wmax>0$.

\emph{Step E (few hits).} Let $0<\gamma\le(\rhoK-\muinf)/\Wmax$ be such that $g(t)\ge\gamma t$ for every
$t\ge t_1$, for some finite random $t_1>t_0$; Step~D shows that such $\gamma$ exist. Let
$d_1=\varsigma\gamma/R_{\max}$, $d_2=\varsigma(N_c/R_{\max}+1)$ and $\vartheta\in(0,d_1)$. Let $r$ be a follow-up
sent at a time $S\ge t_1$ and admitted with its item at its first admission, at the time $A$. Its previous turn
completes at an event of the process, and the state just before its send is current at $S$, so
$|\mathrm{Out}(S^-)|\ge g(S)\ge\gamma S$; by Lemma~\ref{PE:lem-order}\,\ref{PE:lo-wait}, $A-S\ge d_1S-d_2$. Let
$u\ge\max(t_1,d_2/(d_1-\vartheta))$. A follow-up admitted with its item at its first admission at a time
$A\in[u,(1+\vartheta)u)$ was sent at a time $S<u$: either $S<t_1$, or $S\le(A+d_2)/(1+d_1)<u$. In the event state
after the last event before $u$ it waits, has never been admitted, and its item is resident. As in Step~A, each of
these follow-ups holds the item of its previous turn, of size at least $x_{\min}$ (H2), and a session holds at most
one idle item; by (Inv) there are at most $N_c$ of them. So at most $N_c$ such admissions fall in
$[u,(1+\vartheta)u)$ for every large $u$, and $\limsup_t\mathrm{Hits}(t)/\log t\le N_c/\log(1+\vartheta)$ (the
finitely many follow-ups whose previous turn does not
complete at an event of the process do not change the limit). In particular $H(t)/t\to0$,
and~\eqref{PE:S-growth} gives $\liminf_tg(t)/t\ge(\rhoK-\muinf)/\Wmax$. This is \ref{PE:S-gen-b}:
$\outreq(t)\ge g(t)$, $n(t)\ge\outreq(t)$, and the sessions with a waiting request are at least
$\outreq(t)-R_{\max}$. So every $\gamma<(\rhoK-\muinf)/\Wmax$ is admissible above; letting $\vartheta\uparrow d_1$ and
$\gamma\uparrow(\rhoK-\muinf)/\Wmax$ gives \ref{PE:S-gen-c}. Under \textup{(S$_*$)}, for
$\epsilon\in(0,\rhoK-\mustar)$, \textup{(U$_\infty$)} holds with $\muinf=\min(\mustar+\epsilon,\muhi)$ and
$b'=b'_\epsilon$; let $\epsilon\downarrow0$ along a sequence.
\end{proof}

\subsubsection{The place in arrival order, for an arbitrary initial state}\label{PE:S-place}
Under \textup{(Place)} with an arbitrary initial state, \textup{(Ahead)} can fail, and with it
Lemma~\ref{PE:lem-order}\,\ref{PE:lo-ahead}. But $\mathcal W=\emptyset$ in
Lemma~\ref{PE:lem-order}\,\ref{PE:lo-cert} still holds. Under \textup{(Place)} the queue is sorted by $\prec$ in
every event state: the waiting requests of the initial state stand in the order $\prec$, a send appends a request
that follows every request sent before, a preemption inserts the request at its place, and an admission removes the
head. A request $q\in\mathcal W$ was inserted behind $r$; but $q\in\mathrm{Out}(S^-)$ was sent before $r$, and
\textup{(Place)} puts it before $r$. So (4a) of the proof of Theorem~\ref{PE:thm-up} holds. Under
\textup{(Owe$^+$)}, Lemma~\ref{PE:S-lem-win} holds for every position rule. Hence Steps~3 to~6 of that proof go
through with $R_{\max}+\bar I$ in place of $R_{\max}$ and the valuation of
Lemma~\ref{PE:S-lem-win}\,\ref{PE:S-win-c}: \emph{Theorem~\ref{PE:thm-up} holds under \textup{(Place)} for every
initial state when the works obey \textup{(Owe$^+$)}}, with
$v_\delta=\max(b',\poolM/x_{\min})+C_G/\Wmax+R_{\max}+\bar I+\muhi(\eta C_H+a_\delta)/c_{\min}$. Under
\textup{(Owe)} alone and an arbitrary initial state the statement is not proved here.

\subsubsection{The system empties: proof of Theorem~\ref{PE:thm-low}\,\ref{PE:thm-low-c}}\label{PE:S-empty}
Assume the hypotheses of Theorem~\ref{PE:thm-low}, with \textup{(K)} and \textup{(Sat$^m$-1)}, whose constant is
$\muone$. Let $A_0$ be an integer with $P(\mathrm{Poisson}(\lambda)>A_0)\le\psi/4$, $N''=\hat N+A_0$, $s_0$ an
integer with $s_0>(\Theta N''\Wmax+C_L)/\muone+N''(K-1)$, and
\begin{equation}\label{PE:S-ce}
\delta_\Theta=\big(1-e^{-1/\bar z}\big)^{N''(K-1)}e^{-\lambda(s_0+1)},\qquad c_\Theta=\frac{\delta_\Theta\,\psi}4.
\end{equation}
\emph{Step 1 (integer times with few sessions).} Let $\mathcal G$ be the set of the integers $m\ge t_B+1$ with
$n(m)\le N''$ and $\sigma_0<m$. The number of $m\le n$ such that $[m-1,m)$ contains a $u$ with $n(u)\le\hat N$ is at
least $|\{u\le n:n(u)\le\hat N\}|$; for such $m$, $n(m)\le\hat N+N_{\rm arr}(m-1,m]$. The numbers
$N_{\rm arr}(m-1,m]$, $m\ge t_B+1$, are i.i.d.\ Poisson($\lambda$), so by the strong law the integers $m$ with
$N_{\rm arr}(m-1,m]>A_0$ have density at most $\psi/4$; and $\sigma_0<\infty$. With
Theorem~\ref{PE:thm-low}\,\ref{PE:thm-low-b}, $\liminf_n\frac1n|\mathcal G\cap[0,n]|\ge\psi/2-\psi/4=\psi/4$ almost
surely.

\emph{Step 2 (the emptying event).} For an integer $m\ge t_B$ let $\Gamma_m$ be the set of the tool calls
$c=(j,k)$, $k<T_j$, of the sessions $j$ present in $X(m)$ that have not ended at $m$ (in progress or not started);
it is an $\mathcal F_m$-measurable finite random set with at most $n(m)(K-1)$ elements, and on $\{\sigma_0<m\}$ it
does not meet $\mathcal C_0$. Let
\begin{multline*}
E_m=\{m\in\mathcal G\}\cap\{\text{no arrival in }(m,m+s_0+1]\}\\
\cap\{R_c(m)<1\text{ for every }c\in\Gamma_m\}.
\end{multline*}
Decomposing over the countably many values of $\Gamma_m$ and applying
Lemma~\ref{PE:S-lem-cond}\,\ref{PE:S-cond-c} with $y=1$ and $f=\mathbf 1\{\text{no epoch in }(0,s_0+1]\}$ gives,
for every $\mathcal E\in\mathcal F_m$, $P(E_m\cap\mathcal E)\ge\delta_\Theta\,P(\mathcal E\cap\{m\in\mathcal G\})$:
almost surely $P(E_m\mid\mathcal F_m)\ge\delta_\Theta\mathbf 1\{m\in\mathcal G\}$.

\emph{Step 3 (on $E_m$ the system is empty on $[m+s_0,m+s_0+1]$).} On $E_m$ no session arrives in
$(m,m+s_0+1]$, so $n$ does not increase there. Suppose $n(m+s_0)\ge1$; then $n\ge1$ on $[m,m+s_0]$. Let $R$ be the
set of the $u\in[m,m+s_0]$ at which a request runs and $Q$ its complement in $[m,m+s_0]$. By (Sat$^m$-1) and
\textup{(Spend)}, $\muone|R|\le\int_m^{m+s_0}\sigmam\le\Theta\tilde V^m(m)+C_L\le\Theta N''\Wmax+C_L$. At $u\in Q$ no
request runs, so none waits (by (I), as in the proof of Theorem~\ref{PE:thm-low}), and every session present is in
a tool call $c$, with $u\in[L_c,\Gamma_c)$; this session was present at $m$, and $c$ had not ended at $m$, so
$c\in\Gamma_m$. The part of $[L_c,\Gamma_c)$ after $m$ has length $R_c(m)<1$. So $|Q|\le|\Gamma_m|\le N''(K-1)$, and
$s_0=|R|+|Q|\le(\Theta N''\Wmax+C_L)/\muone+N''(K-1)<s_0$, a contradiction. So $n(m+s_0)=0$, and $n$ stays $0$
until the next arrival, after $m+s_0+1$.

\emph{Step 4 (density).} $E_m$ need not be an event of the path up to a finite time: it contains tool times of tool
calls that may not have ended. Let
\begin{multline*}
E'_m=\{m\in\mathcal G\}\cap\{\text{no arrival in }(m,m+s_0+1]\}\\
\cap\{n(m+s_0)=0\}\ \in\ \mathcal F_{m+s_0+1}.
\end{multline*}
By Step~3, $E_m\subseteq E'_m$, so $P(E'_m\mid\mathcal F_m)\ge\delta_\Theta\mathbf 1\{m\in\mathcal G\}$ by Step~2;
and on $E'_m$ the system is empty on $[m+s_0,m+s_0+1]$. Let $p=s_0+1$. For each residue $r$ modulo $p$, the indicators
$\chi_j=\mathbf 1_{E'_{r+jp}}$ are $\mathcal F_{r+(j+1)p}$-measurable and bounded, so by the strong law for
martingale differences, Lemma~\ref{A:TS-LemM},
$\frac1J\sum_{j<J}(\chi_j-P(E'_{r+jp}\mid\mathcal F_{r+jp}))\to0$ almost surely. Summing over the residues,
$\liminf_n\frac1n|\{m\le n:E'_m\}|\ge\delta_\Theta\liminf_n\frac1n|\mathcal G\cap[0,n]|\ge\delta_\Theta\psi/4$. The
intervals $[m+s_0,m+s_0+1]$ of empty time given by the $E'_m$ overlap only at end points. Hence
$\liminf_t\frac1t|\{u\le t:n(u)=0\}|\ge\delta_\Theta\psi/4=c_\Theta$. Clause \ref{PE:thm-low-c} is proved for
exponential tool times only.

\subsubsection{Three servers: Theorem~\ref{PE:thm-low} and
Propositions~\ref{PE:prop-edge} and~\ref{PE:prop-back}}\label{PE:S-servers}
\emph{\textup{(S1)} The factor $1+\kappa$ of Theorem~\ref{PE:thm-low} cannot be improved.} Take an instance with
all sizes~1, $\poolM=1$, $c^h_k=c^m_k$ for every $k$ and the empty initial state, and $\lambda>\lmiss/(1+\kappa)$.
Fix $\epsilon_1\in(0,1)$ with
$\lambda>\lmiss/(1+(1-\epsilon_1)\kappa)$. One request runs at a time, because $\poolM=1$. The server admits the
head as soon as it fits and serves it at rate~1; it preempts each of the first $\kappa$ runs of every request at
the instant at which the service received in the run reaches $1-\epsilon_1$ times its work; nothing is left, the
request returns to the head and is admitted again at once, with the miss work; its run number $\kappa+1$ is not
preempted. The initial state is empty, so every run is admitted at an event of the process; a preempted run, of
work at least $c_{\min}$, has received $1-\epsilon_1$ times its work at rate~1, so \textup{(Run-$\varsigma$)} holds
with $\varsigma=(1-\epsilon_1)c_{\min}$. \textup{(Owe)} holds, and the
rate is~1 whenever a request runs, so (I), (Hi), (Sat$^m$-1) and (S$_*$) hold with $\mustar=1$. A request $(j,k)$
that completes has received $(1+(1-\epsilon_1)\kappa)c^m_k$, so a session $j$ that has left has received
$W'_j=(1+(1-\epsilon_1)\kappa)\sum_{k\le T_j}c^m_k\le(1+\kappa)\Wmax$, and the service delivered by $t$ is at most
$t$. Hence the fresh sessions present at $t$ have $\sum W'_l\ge\sum_{l\le N(t)}W'_l-t$, so
$n(t)\ge(\sum_{l\le N(t)}W'_l-t)/((1+\kappa)\Wmax)$, and by the strong law
\[\liminf_{t\to\infty}\frac{n(t)}t\ \ge\ \frac{\lambda(1+(1-\epsilon_1)\kappa)/\lmiss-1}{(1+\kappa)\Wmax}\ >\ 0.\]
$n_{\rm tool}(t)/t\to0$ by Lemma~\ref{PE:S-lem-tool}\,(b), so the same bound holds for $\outreq(t)/t$.

\emph{\textup{(S2)} Proposition~\ref{PE:prop-edge}\,\ref{PE:edge-d}.} Let $b_p\ge2$, and take an instance with
the empty initial state. The server admits the head as soon as it fits and serves at the total rate~1. In a state
with fewer than $b_p$ outstanding requests it gives the
whole rate to the running request admitted last and preempts that request as soon as it has received half the work
of its run, at once if it has received more; nothing is left, the request returns to the head, and every later run
has the miss work. In a state with at least $b_p$ outstanding requests it does not preempt, and the whole rate goes
to one running request, chosen at each event and kept until the next event. The initial state is empty, so every
run is admitted at an event of the process; a preempted run has received at least half its work, at least
$c_{\min}/2$, at a rate at most~1. So \textup{(Deep)} holds, \textup{(Run-$\varsigma$)} holds with
$\varsigma=c_{\min}/2$, and the rate is~1 whenever a request runs. Between two
consecutive events the service of one run only increases, so at most one completion falls due at an instant; a
completion that is due comes before the server's candidate, by \textup{(Run-$\varsigma$)}, and arrivals and sends at
that instant only raise the count. So a run that reaches its work while at least $b_p$ requests are outstanding
completes from a state with at least $b_p$, and leaves at least $b_p-1\ge1$. In a state with fewer than $b_p$ only
the run admitted last is served, and it is stopped when it has received half its work, or at once if it has already
received more; in both cases it has received less than its work, because a completion that was due came first. So
no completion leaves the system empty, at any arrival rate. The restriction on the rate is needed: if the rate
could be shared in any way while at least $b_p$ requests are outstanding, two runs could reach their work at the
same instant (with $b_p=2$ and unit works: $A$ has received $1/4$ when $B$ arrives, and the rates are $3/7$ and
$4/7$); after the first completion one request would be outstanding with its work received, its completion would
come before the server's preemption, and the system would empty.

\emph{\textup{(S3)} Proposition~\ref{PE:prop-back}\,\ref{PE:back-a}.} The server serves the only running request at
rate~1 and admits the head at once when no request runs. It has two modes. In the mode \textsc{normal} it does not
preempt. When a non-final turn $(i,k)$ completes in the mode \textsc{normal}, at the time $L$, the mode becomes
\textsc{protect}$(i)$, until the follow-up $r=(i,k+1)$ is admitted; in this mode every other request that is
admitted is preempted when its run has lasted $\varsigma$, leaves nothing, re-enters at the back, and has the miss
work again. When $r$ is admitted the mode is \textsc{normal} again.
(1) \emph{In the mode \textnormal{\textsc{protect}}$(i)$ the item of $i$ is not evicted.} A request admitted in this mode other
than $r$ is preempted before it completes, since its work is at least $c_{\min}>\varsigma$ and the rate is~1. So no
turn completes in this mode, the preemptions leave nothing, and the item of $i$, inserted at $L$, stays the most
recent idle item. Every admission in this mode happens with no request running and evicts idle items in increasing
recency until one reservation and the idle items fit in $\poolM\ge2$; the most recent idle item stays.
(2) \emph{The mode ends, with a hit.} $r$ is sent at $S=L+Z_{i,k}<\infty$ and joins the end of the queue. From then
on the requests before it are admitted one after the other, each run lasts $\varsigma$, and each preempted request
re-enters behind $r$, as does every request sent later. After finitely many runs $r$ is the head and is admitted,
with its item by (1).
(3) \emph{Every follow-up is such an $r$.} Every completion is in the mode \textsc{normal}, by (1), and an admitted
follow-up runs to its end, because it is the only running request and the mode is \textsc{normal} until it
completes. So every preempted run is a first turn, which removed no item at its admission: the server obeys (S) as
well as (E).
(4) \emph{Infinitely many follow-ups are sent.} Otherwise the mode is \textsc{normal} from some time on; then the
server is a single-server FCFS queue without preemption that is never idle while a request waits, every service
lasts at most $\max_kc^m_k$, and every waiting request is completed after finitely many services. Almost surely
infinitely many sessions with at least two turns arrive ($G_2>0$), and the first turn of one that arrives after
that time completes in the mode \textsc{normal} and starts a mode \textsc{protect}: a contradiction.
For every $N$, a send with $N$ requests of other sessions outstanding has positive probability ($N$ sessions arrive
while the first turn of a session with two turns runs) and ends with a hit. The server holds the head while a
request runs, which item~\ref{A:modelK-fcfs} of Definition~\ref{A:modelK} allows. For a server that admits the head
as soon as it fits, take $\poolM=3$, every reservation of size~2 and every item of size~1: then one request runs at
a time under that rule, an admission with no request running leaves the most recent idle item in the pool, and (1)
to (4) hold as written.

\subsubsection{Completions in a window at the back, under \textup{(Owe)} alone}\label{PE:S-bank}
\begin{example}\label{PE:S-ex-bank}
$\poolM=1$ and all sizes~1, so one request runs at a time; $T\equiv1$ and $c^m_1=c^h_1=1$, so $c_{\min}=1$; the rate
is~1 while a request runs, so $\muhi=1$; $\varsigma=1/2$; the initial state is empty and $n\ge3$ burst sessions
arrive at time~0. Consider a path with no Poisson arrival before the time $n$, an event of positive probability,
and fix $\epsilon\in(0,1/2)$. The server admits the head at once when no request runs, preempts the first run of
each burst request when the run has lasted $1-\epsilon\ge\varsigma$, leaves nothing, and sends the request to the
back; the stopped run still owed $\epsilon$. From the time $n(1-\epsilon)$ on, each request is at the head in turn,
is resumed with the work $w'=\epsilon$, and is not preempted again. \textup{(Owe)} holds:
$w-\omega=\epsilon\le w'\le c^m_1$. The second half of \textup{(Owe$^+$)} fails: $w'<c_{\min}$ and its session holds
no item. The $n$ requests complete at times in $[n(1-\epsilon),n]$, a window of length $n\epsilon$, while a bound of
the form~\eqref{PE:S-win} would allow $R_{\max}+\bar I+\muhi n\epsilon/c_{\min}=1+\bar I+n\epsilon$
completions; $n$ and $\epsilon$ are free, so no constant in place of $\bar I$ will do. The example shows
no more than this: it does not show that
Proposition~\ref{PE:prop-back}\,\ref{PE:back-b} fails under \textup{(Owe)}.
\end{example}

\subsection{Retraction: preemption with recomputation}\label{RT:sec}

\ModelK{} has no preemption (App.~\ref{A:sub-A3}). Both engines can stop a running request when the pool runs out
and compute it again later. This section adds that step to \modelK{}, as a \emph{retraction}, and says which
statements of App.~\ref{app:model} survive it. The sufficient half of the hit rule survives every variant. The miss
certificate survives when a retracted request returns to the head of the queue. It fails when the request goes to
the back of the queue and leaves nothing in the pool, for every count of outstanding requests, and it holds again, with a larger count, when the request
leaves its context behind (Proposition~\ref{RT:prop1}). Where a certificate holds, the trap above the threshold
holds, whatever amount of work is discarded: with the printed constants under re-entry at the head with (E) or (S),
and with a changed valuation or a larger count otherwise (Proposition~\ref{RT:prop2}). The lower side fails as printed.
It holds when its rate bounds count only the service that is not discarded later (Proposition~\ref{RT:prop3}).

\paragraph{What the two engines do.}
What follows is read from the public source code of the two versions used here; the names are theirs.
\emph{SGLang 0.5.22.} Before each decode step, \fpath{Scheduler.update_running_batch} asks whether the step fits,
evicting unlocked cache entries as far as needed (\fpath{ScheduleBatch.check_decode_mem}). If it does not,
\fpath{ScheduleBatch.retract_decode} takes running requests out one at a time, the one with the fewest decoded
tokens first, until the rest fits or one request is left. For each, \fpath{release_kv_cache} frees the cache
positions of its decoded tokens and unlocks its prompt in the prefix tree. The prompt was inserted there after the
prefill (\fpath{checkpoint_kv_cache}); it stays cached and is evicted like any idle entry, in LRU order. The decoded
token ids are kept. The request joins the \emph{back} of the waiting queue (\fpath{Scheduler._add_request_to_queue}),
and FCFS does not reorder the queue. When it is admitted again, its prompt and its decoded ids are matched against
the tree. A waiting request that does not fit waits, and nothing is retracted for it.
\emph{vLLM 0.32.0.} In each step \fpath{Scheduler.schedule} first gives every running request the blocks of its next
step (\fpath{KVCacheManager.allocate_slots}). If the free blocks do not suffice, cached blocks that no request uses
counting as free, it preempts the running request admitted last (\fpath{Scheduler._preempt_request}): the blocks are
freed, the count of computed tokens is set to zero, and the request goes to the \emph{front} of the waiting queue
(\fpath{FCFSRequestQueue.prepend_request}). A freed block keeps its hash until it is handed out again, the last
blocks of a request first (\fpath{BlockPool.free_blocks}); so a preempted request finds again what was not reused and
computes the rest again. No waiting request is admitted in a step that preempted. So both engines discard work,
neither discards at once what the request had cached, vLLM puts the request at the front of the queue, and SGLang at
the back.

\paragraph{Admission, matching and eviction: the functions read.} App.~\ref{app:hypotheses} reports what
a reading of the two engines' scheduler and cache code, under our tests' flags, found against the hypotheses; these are
the functions it read. At SGLang 0.5.22, admission is in \fpath{Scheduler.get_new_batch_prefill} with
\fpath{SchedulePolicy} (first-come policy, no sorting) and \fpath{PrefillAdder}; matching is \fpath{match_kv_cache} in
the cache's common module, and a finished request is inserted by \fpath{release_kv_cache}; eviction of unlocked leaves
is in the full component of the unified radix tree (its device-eviction functions); retraction is
\fpath{ScheduleBatch.retract_decode}, called from \fpath{Scheduler.update_running_batch}. At vLLM 0.32.0, admission is
in \fpath{Scheduler.schedule} over the first-come request queue; matching is \fpath{KVCacheManager.get_computed_blocks}
over chained hashes of 16-token blocks; eviction is \fpath{BlockPool.get_new_blocks}, which pops the free-block queue to
which freed blocks are returned in reverse order; preemption is \fpath{Scheduler._preempt_request}, choosing the
request admitted last.

\paragraph{How often it happened in the scored runs (post hoc).}
We counted retractions and preemptions in the \num{RTRUNS} scored runs of the burst tests and the rescue test, from
each run's server log and from the engine's own counters, which the client recorded every 5\,s. In the
\num{RTSGRUNS} SGLang runs, of which \num{RTSGLOST} lost their hits and \num{RTSGKEPT} kept them, no request was
retracted. The evidence is the server logs: the engine writes a warning line at every decode step that retracts,
and no log has it. The engine's gauge of retracted requests, which is set at such a step and was read only every
5\,s, supports this: it is zero in all \num{RTSGSCR} samples. In the \num{RTVLLOST} vLLM runs of the burst arm, all
of which lost their hits, the engine's counter shows \num{RTVLPRE} preemptions a run: \num{RTVLPRESUM} in all,
\num{RTVLPREPCT} of the \num{RTVLPREREQ} requests they completed, none before the burst and \num{RTVLPRELATE} more
than 600\,s after it began. The \num{RTVLKEPT} other vLLM runs (no burst, or the burst with the cap) kept their hits
and had \num{RTVLKEPTPRE} preemptions in all, both in runs with the cap, after the burst. These counts were made after
the runs were scored; no test had a criterion on them. The runs of the lifetime, bracket and recovery tests were not
counted.

\paragraph{The model with retraction.}
\begin{definition}[\ModelK{} with retraction]\label{RT:def}
\ModelK{} (Definition~\ref{A:modelK}) with these additions.
\begin{enumerate}[label=\arabic*., ref=\arabic*, leftmargin=*, itemsep=1pt]
\item\label{RT:def-run} \emph{Runs.} The server's candidate next event (item~\ref{A:modelK-con}) may also be the
\emph{retraction} of a running request. A \emph{run} of a request lasts from one of its admissions to its next
retraction or to its completion; a request may have several runs. The work rule (C) is read per run: the work $w$ of
a run is fixed at its admission, the request is served only while it runs, and it completes when the service
received in its current run reaches $w$. At a retraction of $q$ the request leaves the running set, its reservation
$e_q$ is released, the service of the run is discarded, and $q$ waits again. A candidate retraction is legal only if
the request runs and its run has lasted at least $\varsigma$, for a fixed $\varsigma>0$, the length of a run being
measured from the later of its admission and time~0; for a request that runs in the initial state, whose admission
is not an event of the process, the admission of its first run is read as event~0. The truncated rule of
App.~\ref{A:sub-A2} drops an illegal candidate retraction as it drops an illegal candidate admission.
\item\label{RT:def-queue} \emph{The queue.} The waiting requests form a list, the \emph{queue}. A request that is
sent joins it at the end, and only its first element, the head, may be admitted (item~\ref{A:modelK-fcfs}). The
order $\prec$ stays the order of the sends. A retracted request is put before every waiting request (re-entry at the
head, (H)), or after every waiting request (re-entry at the back, (B)).
\item\label{RT:def-leave} \emph{What a retraction leaves.} At the retraction of a run of $q=(j,k)$ the server leaves
in the pool either nothing or one idle item of session $j$, of a size $y\in(0,e_q]$ and with a recency that is an
event not later than the retraction. The leave rule is (E), \emph{evicted}: nothing is ever left; or (S),
\emph{stays}: the item that the run removed at its admission, if it removed one, is put back with its size and its
recency, and nothing else is ever left; or (G), \emph{general}: any rule as above, for example one that leaves the
context the run has computed. Items of equal recency are evicted in the fixed order of labels (item~\ref{A:modelK-con}).
\item\label{RT:def-adm} \emph{Admissions.} Every admission, the first or a later one, follows
item~\ref{A:modelK-lru}: if the session's item is resident it is removed from the idle set, and the admission is
\emph{with the item}; otherwise it is \emph{without}; then idle items are evicted in increasing recency until (Inv)
holds. The first admission of a follow-up is a hit, with work $c^h_k$, if it is with the item, and a miss, with work
$c^m_k$, if not. The work $w'$ of a later run obeys (W$_{\rm re}$): $c_{\min}\le w'\le c^m_k$ and $w'\ge w-\omega$,
the work that the request still owed when its previous run, of work $w$ and received service $\omega$, was
retracted. Under (E) and (S) every run has the work of (C): $c^h_k$ with the item, $c^m_k$ without.
\item\label{RT:def-ref} \emph{Refresh} (an option, (F$_w$) with an integer $w\ge1$; used only in
Lemma~\ref{RT:lem-refresh} and in the last clause of Proposition~\ref{RT:prop2}). The candidate may also be a
\emph{refresh}: the idle item of a session whose request stands among the first $w$ of the queue gets the recency of
that event. It is legal only if that item was not refreshed during the last $\varsigma$.
\end{enumerate}
The rules of items~\ref{RT:def-queue} to~\ref{RT:def-ref} are, like the candidate, measurable functions of
$(\mathcal E_n,U)$ defined on every history, and (W$_{\rm re}$) holds on every history. The miss-valued rate $\sigmam$ uses the work of the current run. $\mathrm{Hits}$,
$\mathrm{Fol}_a$, $\mathcal T_{t_0}$ and $\mathcal B_{t_0}$ are read for first admissions: $\mathcal T_{t_0}$ is the
event that no follow-up sent at a time $>t_0$ is admitted with its item at its first admission.
\end{definition}
In \modelK{} a reservation covers the completion, so no step of a running request can fail for lack of room, and
nothing forces a retraction: the server retracts at will, and the statements below hold for every such rule. An
engine retracts because it does not reserve the whole completion at admission. Under (E) and (S) the works of (C)
obey (W$_{\rm re}$), and a follow-up first admitted without its item is admitted without it at every later
admission (Proposition~\ref{RT:prop1}\,(d)); so $\mathcal T_{t_0}$ is then the event of App.~\ref{A:sub-A1}. Under
(G) a request can be admitted again with the item that its own retracted run left; (W$_{\rm re}$) then says that
this saves no more work than the run had received.

\begin{lemma}[The construction with retraction\qstatus{RTLEM}{; }{}]\label{RT:lem0}
For every process built by the construction of Definition~\ref{RT:def} (either re-entry rule, any leave rule, any
rate rule that is locally integrable on every history, any miss-declaration rule, with or without (F$_w$)), on every
path with finitely many arrivals in bounded time:
\begin{enumerate}[label=(\roman*), ref=\thetheorem(\roman*), leftmargin=*, itemsep=1pt]
\item\label{RT:lem0-lf} finitely many events occur in bounded time; without (F$_w$), with $R(t)$ as in
Lemma~\ref{A:LL-FactLF}, at most $B+N(t)+I_0+(4+3t/\varsigma)R(t)$ events other than event~0 occur at times $\le t$;
\item\label{RT:lem0-inv} (Inv) holds in every event state, a session holds at most one idle item, and none while
its request runs; at most $R_{\max}$ requests run;
\item\label{RT:lem0-ord} the requests that have never been admitted stand in the queue in the order of their sends,
and a request is admitted for the first time only after every request sent before it has been admitted;
\item\label{RT:lem0-head} under (H), in an event state whose head has never been admitted, no retracted request
waits.
\end{enumerate}
\end{lemma}
\begin{proof}
(i) The runs of one request, each taken from the later of its admission and time~0 to its end, are disjoint
intervals of $[0,\infty)$, and a retracted run has length at least $\varsigma$ (Definition~\ref{RT:def}, the initial
runs included); so the $m$-th retraction of a request is at a time $\ge m\varsigma$, and a request has at most
$t/\varsigma$ retractions and $1+t/\varsigma$ admissions at times $\le t$, one send and at most one completion. The
requests of the initial state are among the $R(t)$ requests of Lemma~\ref{A:LL-FactLF}.
An eviction removes an idle item that was in the initial state, was inserted at a completion, or was left at a
retraction. Arrivals are counted as in Lemma~\ref{A:LL-FactLF}; the sum is the bound. With (F$_w$), each of these
finitely many items is refreshed at most $1+t/\varsigma$ times.
(ii) By induction over the events, as in the proof of Lemma~\ref{A:T1-TruncAdm}\,(ii). The new case is a retraction:
the reservation $e_q$ leaves, at most an item $y\le e_q$ enters, and the session had no idle item while $q$ ran. At
an admission the session's idle item, inserted or left, is removed first, so a session never holds two. A refresh
changes no size.
(iii) By induction: a send puts a request at the end, a retraction inserts a request that has been admitted, and an
admission removes the head; so two requests that have never been admitted keep the order of their sends. A request
admitted for the first time is the head, so no request that has never been admitted stands before it. Waiting
requests of the initial state count as never admitted and running ones as admitted (item~\ref{A:modelK-init}).
(iv) Under (H) the queue is, by the same induction, the retracted waiting requests followed by those never
admitted.
\end{proof}

\paragraph{The hit rule and the certificate.}
The notation is that of App.~\ref{A:sub-A3}: $r=(i,k+1)$ is a follow-up whose previous turn completes at an event
$L$ of the process, $S$ is its send, $s_i=x_{i,k}$, and $\mathcal R$, $J$, $q^*_j$, $D^+$, $D^-$, $D^-_{\rm free}$,
$\mathrm{Out}(S^-)$ and $\underline x_q$ are as there. $A$ is now the \emph{first} admission of $r$.

\begin{proposition}[The hit rule and the certificate with retraction\qstatus{RTCERT}{; }{}]\label{RT:prop1}
In \modelK{} with retraction and without refresh, for any server obeying Definition~\ref{RT:def}, on every locally
finite path:
\begin{enumerate}[label=(\alph*), ref=\thetheorem(\alph*), leftmargin=*, itemsep=1pt]
\item\label{RT:prop1-a} \emph{Sufficient for a hit.} Under either re-entry rule and any leave rule, in either mode:
if $D^++s_i\le\poolM$, then $r$ is admitted with its item at $A$.
\item\label{RT:prop1-b} \emph{The certificate, re-entry at the head.} Under (H) and any leave rule: in keep mode, if
$r$ is admitted with its item at $A$, then $D^-+s_i\le\poolM$; in free mode, $D^-_{\rm free}+s_i\le\poolM$. Hence
Lemma~\ref{A:ST-A2b} holds for the first admission: in keep mode, if $\sum_{q\in\mathrm{Out}(S^-)}\underline
x_q+s_i>\poolM$, in particular if at least $\poolM/x_{\min}$ requests of other sessions are outstanding at $S^-$,
then $r$ misses at $A$.
\item\label{RT:prop1-c} \emph{Re-entry at the back.} Let $\mathcal W$ be the set of the requests of
$\mathrm{Out}(S^-)$ that, just before $A$, wait after a retraction while their session holds no idle item more recent
than $L$. For $q\in\mathrm{Out}(S^-)\setminus\mathcal W$ let $h_q=x_q$, or, if $q$ waits just before $A$, the size
of its session's idle item. In keep mode, under either re-entry rule: if $r$ is admitted with its item at $A$, then
$\sum_{q\in\mathrm{Out}(S^-)\setminus\mathcal W}h_q+s_i\le\poolM$. Under (B) every request of $\mathcal W$ was
retracted between $S$ and $A$, so $|\mathcal W|$ is at most the number $N_{\rm ret}(S,A)$ of retractions in that
interval; under (B) with (E) or (S), every $h_q$ is at least $x_{\min}$, and $r$ misses at $A$ whenever
$x_{\min}\,(|\mathrm{Out}(S^-)|-N_{\rm ret}(S,A))+s_i>\poolM$. Under (B),
if every retraction leaves an item of size at least $\underline y$ whose recency is not earlier than the admission
of its run, then every request of $\mathcal W$ runs in the event state at $L$, so $|\mathcal W|\le R_{\max}$, and
$r$ misses at $A$ whenever $\min(x_{\min},\underline y)\,(|\mathrm{Out}(S^-)|-R_{\max})+s_i>\poolM$. Under (B) with
(E) or (S), the statements of (b) can fail.
\item\label{RT:prop1-d} \emph{Later admissions.} Under (E), every admission of $r$ after the first is without its
item. Under (S), if $r$ is admitted without its item at $A$, it is admitted without it at every later admission.
\item\label{RT:prop1-e} \emph{No count at the back when nothing is left.} Under (B) with (E) or (S), in keep mode,
no number of outstanding requests guarantees a miss: for every integer $N\ge1$ there is a server obeying
Definition~\ref{RT:def} and (I), which admits the head whenever fewer than two requests run and turn~1 of a fixed
session $i$ does not run, with $\poolM=3$ and all sizes~1, and a path on which
a follow-up of session $i$ sent while $N$ requests of other sessions are outstanding is admitted with its item at
its first admission.
\end{enumerate}
\end{proposition}
\begin{proof}
Session $i$ holds one idle item on the event interval $(L,A)$, the item $s_i$ inserted at $L$: an item that a run of
$(i,k)$ left was removed at the next admission of $(i,k)$ or evicted (Lemma~\ref{RT:lem0-inv}). It has recency $L$,
and it leaves the pool before $A$ only by an eviction at an admission, first or later, of another request.

\emph{Step 0.} A request has an admission before $A$ if and only if it precedes $r$ in $\prec$. Indeed, by
Lemma~\ref{RT:lem0-ord} a request sent after $S$ is admitted for the first time after $r$ is, and every request sent
before $S$ has been admitted when $r$ is admitted for the first time; requests of the initial state precede $r$ and
run or are admitted before $A$.

\emph{(a)} Suppose $i$'s item is evicted at an admission of a request $q$ at an event $u\in(L,A)$. As in the proof
of Lemma~\ref{A:ST-A1}\,(a), every idle item with recency before $L$ is gone and the eviction is needed, so the
reservations of the requests running at $u$, $e_q$, the idle items still resident (each with a recency not before
$L$) and $s_i$ sum to more than $\poolM$. None of these terms other than $s_i$ belongs to session $i$, whose only outstanding request between
$L$ and $A$ is $r$, not yet admitted. A request $p$ running at $u$ has an admission before $A$, so $p\prec r$
(Step~0), and it is not completed before $L$; the same holds for $q$. A resident idle item of another session was
inserted at a completion, an event other than $L$ and not before it, hence after $L$, of a request admitted before
$u$; or it was left at the retraction of a request $p$, an event not earlier than the recency, hence after $L$; so
$p$ is not completed before $L$, and $p\prec r$ by Step~0. So every term other than $s_i$ belongs to a request of $\mathcal R$. Each session contributes at most one
term (Lemma~\ref{RT:lem0-inv}; the own item of $q$ was removed before the evictions), and a term of session $j$ is at
most $e_{q^*_j}$: a reservation $e_p$ with $p\preceq q^*_j$ by (H1), an inserted item $x_p\le e_p$ by (H2), a left
item $y\le e_p$ by item~\ref{RT:def-leave}. Hence $D^++s_i>\poolM$.

\emph{(b)} Let $r$ be admitted with its item at $A$, and $j\in J$. By Lemma~\ref{A:ST-Fact0}, whose proof is
unchanged, $q^*_j\in\mathcal R$; by Step~0 it has been admitted before $A$. Just before $A$ the head is $r$, which
has never been admitted, so under (H) no retracted request waits (Lemma~\ref{RT:lem0-head}): $q^*_j$ runs, and
holds $e_{q^*_j}\ge x_{q^*_j}$, or it has completed, at an event after $L$. In the second case its item (keep mode,
or free mode with $j\notin F$) has a recency after $L$; it was not evicted, since LRU would have evicted $i$'s item
first; and it was not removed at an admission of $j$'s next request, which is sent after $S$ and so admitted for
the first time after $A$ (Step~0). These objects belong to distinct sessions, and $i$'s item is resident; (Inv)
gives $D^-+s_i\le\poolM$ (resp.\ $D^-_{\rm free}+s_i\le\poolM$). The certificate follows as in the proof of
Lemma~\ref{A:ST-A2b}; and $x_{\min}n+s_i>\poolM$ for every $n\ge\poolM/x_{\min}$, because $s_i>0$.

\emph{(c)} Let $r$ be admitted with its item at $A$ and $q\in\mathrm{Out}(S^-)\setminus\mathcal W$, of session $j$.
Then $q=q^*_j$, $q\prec r$, and $q$ has been admitted before $A$ (Step~0). Just before $A$ it runs, or it has
completed after $S$, hence after $L$, or it waits after a retraction. In the first two cases the argument of (b)
shows that the pool holds an object of session $j$ of size at least $x_q$. In the third, $q\notin\mathcal W$ says
that session $j$ holds an idle item more recent than $L$, of size $h_q$. (Inv) gives the inequality. Under (H) no
request of $\mathrm{Out}(S^-)$ waits just before $A$, as in (b). Under (B), let $q\in\mathrm{Out}(S^-)$ wait just
before $A$ after its last retraction, at $v$. If $v$ were before $S$, $q$ would stand in the queue before $r$ from
$S$ on, since both joined at the end; so $q$ would be admitted between $v$ and $A$, against the choice of $v$. So
$v\in(S,A)$, and $q$ is not admitted between $v$ and $A$, because it stands behind $r$. Distinct requests of
$\mathcal W$ have distinct such $v$, so $|\mathcal W|\le N_{\rm ret}(S,A)$. Under (E) a waiting request of
$\mathrm{Out}(S^-)$ that has been admitted has no idle item in its session: the item, if resident, was removed at
the first admission, no item of the session enters before the request completes, and none is left; so such a request
is in $\mathcal W$, and every $h_q$ is $x_q\ge x_{\min}$. Under (S) an item put back is an item that an admission removed,
a whole-context item of a turn of the session (item~\ref{A:modelK-item}), so its size is at least $x_{\min}$ by (H2);
so again every $h_q\ge x_{\min}$, and
$\sum_{q\in\mathrm{Out}(S^-)\setminus\mathcal W}h_q\ge x_{\min}(|\mathrm{Out}(S^-)|-N_{\rm ret}(S,A))$ gives the
miss. Assume moreover that the
retraction at $v$ left an item of size at least $\underline y$ whose recency is not earlier than the admission $a_q$
of that run. If $a_q$ is after $L$, this item is more recent than $i$'s; it is resident just before $A$, since LRU
would have evicted $i$'s item first and $q$ has not been admitted since; so $q\notin\mathcal W$. Hence
$q\in\mathcal W$ implies that $a_q$ is before $L$ and $v$ after $S\ge L$: the run contains the event $L$. At most
$R_{\max}$ requests run in one event state, and each $h_q$ is at least $\min(x_{\min},\underline y)$, which gives the
last inequality.

\emph{An example for the last sentence of (c).} Keep mode, (B), (E) or (S), $\poolM=3$, every reservation and item
of size~1. Session $i$ runs turn~1 together with turn~1 of sessions $a$ and $b$, and completes it at $L$: the pool
holds the reservations of $a_1$, $b_1$ and $i$'s item. Session $c$ sends $c_1$, which the server lets wait
(item~\ref{A:modelK-fcfs} allows it), and $i$ sends $r$ at $S$. Then $a_1$ is retracted and joins the queue behind
$r$, leaving nothing; $c_1$ is admitted (the pool holds $b_1$, $c_1$ and $i$'s item: no eviction); then $r$ is
admitted with its item. But $\mathrm{Out}(S^-)=\{a_1,b_1,c_1\}$ and $\sum_{\mathrm{Out}(S^-)}x_q+s_i=D^-+s_i=4>3$.
Here $\mathcal W=\{a_1\}$. With $\poolM=4$, a second running request $d_1$ of size~1 in place of $b_1$, and $a_1$ and
$c_1$ of size~2, the same happens under a server that admits the head as soon as it fits ($c_1$ does not fit until
$a_1$ is retracted).

\emph{(d)} An item of session $i$ enters the pool between $A$ and the completion of $r$ only as an item left at a
retraction of $r$. Under (E) none is left. Under (S) one is left only by a run that removed an item at its
admission; so if the first run of $r$ was admitted without an item, by induction no later run removes one or leaves
one. The same argument holds for every request. So, under (E) and (S), a later run that is admitted with the item
follows a run that was itself admitted with the item, and both have work $c^h_k$; a later run admitted without it
has work $c^m_k$, the largest work; in both cases the work is at least the work owed before, and the works of (C)
obey (W$_{\rm re}$).

\emph{(e)} The server: unit-rate processor sharing among the running requests, and $\varsigma<c^m_1$, so that no run
of a turn~1 completes before it has lasted $\varsigma$; the head is admitted whenever fewer than two requests run and
turn~1 of session $i$ does not run; a run is retracted when it has lasted $\varsigma$, if its request has never been retracted; no
other retraction. It obeys (I): when nothing runs, the head is admitted at once. Take the path on which session $i$
arrives at time~0 and its turn~1 is admitted at once, sessions $1,\dots,N$ arrive in $(0,L)$ with one turn each and
wait, turn~1 of $i$ completes at $L$, and $Z_{i,1}<\varsigma$ (for instance $Z_{i,1}=0$), so that $r=(i,2)$ is
sent at $S<L+\varsigma$: no run admitted at or after $L$ has been retracted or completed by $S$, and all $N$
requests are outstanding at $S^-$, so $|\mathrm{Out}(S^-)|=N$, and $r$ stands behind those of them that wait. From
$L$ on, at most two reservations of size~1 run, so with $i$'s item the pool holds at most $3=\poolM$ and no
admission evicts anything. Each of the $N$ requests is admitted, runs for $\varsigma$, and is retracted to the back
of the queue, behind $r$, leaving nothing (under (S) its run removed no item, since it is a turn~1); none of them
completes before $r$ is admitted, since its first run is retracted and its second run starts after $r$'s
admission. $r$ becomes the head when the last of the $N$ requests is admitted for the first time; the server
admits it as soon as fewer than two requests run, at the latest when that request is retracted. No admission from
$L$ on evicts anything, so $i$'s item is resident. So $r$ is admitted with its item, although
$x_{\min}N+s_i=N+1>\poolM$ for $N\ge3$.
A server that retracts only when a running request cannot go on never retracts in \modelK{}, whose reservations
cover the completion; the example uses the freedom of item~\ref{RT:def-run}.
\end{proof}

\begin{lemma}[A refresh confined to the first $w$ waiting requests\qstatus{RTREF}{; }{}]\label{RT:lem-refresh}
In \modelK{} with retraction and with the refresh (F$_w$), in keep mode, on every locally finite path, let $r$ be as
in Proposition~\ref{RT:prop1} and admitted with its item at $A$. Under (H), with any leave rule,
$x_{\min}\,(|\mathrm{Out}(S^-)|-(w-1))+s_i\le\poolM$. Under (B), if every retraction leaves an item of size at least
$\underline y$ whose recency is not earlier than the admission of its run,
$\min(x_{\min},\underline y)\,(|\mathrm{Out}(S^-)|-(w-1)-R_{\max})+s_i\le\poolM$.
\end{lemma}
\begin{proof}
Let $u$ be the first event at or after $S$ after which $r$ stands among the first $w$ of the queue; $u$ is not
later than $A$. Until $u$, $i$'s item is not refreshed: session $i$ has no request in the queue during its tool
call, and from $S$ to $u$ its request is not among the first $w$. So in every eviction up to $u$, $i$'s item has
recency $L$, and it is resident in the state after $u$, because it is resident just before $A$. In that state take
$q\in\mathrm{Out}(S^-)$, of session $j$. (1) At most $w-1$ requests stand before $r$ in the queue. (2) If $q$ runs,
it holds $e_q\ge x_q$. (3) If $q$ has completed, it did so after $L$, and its item has a recency after $L$, which a
refresh can only raise; it was not evicted, since $i$'s item would have gone first, and it was not removed by the
session's next request, which was sent after $S$ and stands behind $r$. (4) If $q$ waits behind $r$, it was
retracted after $S$; this cannot be under (H), where a retracted request is put before $r$. Under (B), as in the
proof of Proposition~\ref{RT:prop1}\,(c), either the admission of its last run is after $L$ and the item it left is
resident, of size at least $\underline y$, or that run contains the event $L$, which at most $R_{\max}$ requests do.
(Inv) in the state after $u$ gives both inequalities.
\end{proof}

\paragraph{The trap.}
\begin{proposition}[The trap above the threshold with retraction\qstatus{RTTRAP}{; }{}]\label{RT:prop2}
Take \modelK{} with retraction, re-entry at the head (H), any leave rule with (W$_{\rm re}$), and no refresh.
Assume (K$_{\rm fm}$), keep mode, (C) per run, (R), (Hi), (U$_\infty$) and $\lambda>\muinf\lmiss$. Then
Proposition~\ref{A:UI-St2}, Corollary~\ref{A:UI-St3} and Proposition~\ref{A:UI-St4} hold, with the same constants:
under (E) and (S) as printed; under (G) with $\mathcal T_{t_0}$ read for first admissions
(Definition~\ref{RT:def}) and with $V(t_0)$ valuing a waiting request that has been retracted at the larger of
$c_{\min}$ and the work it owed at its last retraction. Hence clause (ii) of Theorems~\ref{thm:threshold}
and~\ref{A:thm1p} holds for \modelK{} with retraction under (H), in keep mode, read for first admissions under (G).
The proof uses no bound on the number of
retractions or on the work they discard.

\emph{Other rules.} Each set of rules below is taken with (W$_{\rm re}$), and the trap is read for first admissions
with the valuation of the case (G). Call $N_c$ a \emph{certificate count} of a set of rules (re-entry, leave rule, refresh) if, in
\modelK{} with these rules, for any server and on every locally finite path, a follow-up in the scope of
App.~\ref{A:sub-A3} that is sent while at least $N_c$ requests of other sessions are outstanding misses at its first
admission. Then the same statements hold under these rules, with $\poolM/x_{\min}$ replaced by $N_c$ in $v_\delta$
and in $E^\circ_{t_0}$. Under (B), if every retraction leaves an item of size at least $\underline y$ whose recency is
not earlier than the admission of its run, $N_c=\poolM/\min(x_{\min},\underline y)+R_{\max}$ is a certificate count
(Proposition~\ref{RT:prop1}\,(c)), and $N_c+w-1$ is one with the refresh (F$_w$) (Lemma~\ref{RT:lem-refresh}). Under
(H) with (F$_w$), $\poolM/x_{\min}+w-1$ is one. Under (B) with (E) or (S) there is none
(Proposition~\ref{RT:prop1}\,(e)), and the trap can fail: in the model with preemption of the paper,
Proposition~\ref{PE:prop-back} gives a server with (E) and (S) under which almost surely infinitely many follow-ups
hit at their first admission at every arrival rate, and under the full work rule \textup{(Owe$^+$)} the queue still
grows linearly above $\mustar\lmiss$ and the hits at first admission number $O(\log t)$, a count, not a fraction.
\end{proposition}
\begin{proof}
We go through Apps.~\ref{A:sub-A2}, \ref{A:sub-A8} and~\ref{A:sub-A10} in order; every line not
named reads as written.

\emph{The construction and the tools.} The state after an event now lists the queue, the runs with their works and
received service, and the idle items with sizes and recencies; it is a measurable function of the history. A
candidate retraction or refresh is legal or not by Definition~\ref{RT:def}, a measurable condition, and the
truncated rule drops an illegal one. The proofs of Lemmas~\ref{A:T1-TruncAdm}\,(i), \ref{A:ST-N},
\ref{A:T1-PathMeas}, \ref{A:UI-Lem0p}, \ref{A:UI-LemT}\,(i) to (iii), \ref{A:T1-LemG} and~\ref{A:FM-LemS} are
inductions over the event sequence in which the candidate enters only as one measurable function of
$(\mathcal E_n,U)$, the same for the processes compared; they never use its kind. Lemmas~\ref{A:LF-Lem6},
\ref{A:LF-Lem7} and~\ref{A:ST-A0p} rest on these and on two facts that a retraction does not change: a tool call
starts at the completion of its turn and ends at a send. In the proof of Lemma~\ref{A:UI-LemT}\,(iii) the remaining work of a running request is that of its
current run, the same in $X$ and $X''$ while their events agree. Lemma~\ref{A:T1-TruncAdm}\,(ii) and
Lemma~\ref{A:LL-FactLF} are replaced by Lemma~\ref{RT:lem0}. In Lemma~\ref{A:UI-LemT}\,(iv) every run has work at
least $c_{\min}$ by (W$_{\rm re}$). Lemmas~\ref{A:UI-LemC} and~\ref{A:FM-LemC0}: a request that completes in
$(a,a+\ell]$ is, at $a$, in the run that completes, or that run starts after $a$ and receives its whole work, at
least $c_{\min}$, inside the window; the bounds are unchanged.

\emph{The forced-miss process.} In Definition~\ref{A:UI-DefXF}, $\phi_{t_0}$ declares a miss at the first
admission of every follow-up sent after $t_0$; later admissions follow item~\ref{RT:def-adm} in $X$ and in $X^F$.
Under (S) an item that the declaration discards does not count as removed by the run (item~\ref{RT:def-leave}): a
retraction of that run leaves nothing. Without this convention, in $X^F$ the discarded item could be put back and
a later run of the same request admitted with it, with work $c^h_k$ below the $c^m_k$ of the declared run, and the
valuation of the exit bound below could fall. On $E^\circ_{t_0}$ the declaration never discards an item (see
below), so the convention changes nothing where $X^F$ is compared with $X$; and with it, a run of $X^F$ that follows
a declared run is admitted without the item, by the argument of Proposition~\ref{RT:prop1}\,(d).
Lemma~\ref{A:UI-LemA} reads as written, with candidate retractions among the candidate objects. In the proof of
Lemma~\ref{A:UI-LemCpp}, while the events agree the candidate retractions agree, and so do the items left and the
works of later runs, which are the same functions of the same history. At the first admission of a follow-up $r$
sent at $S>t_0$, on $E^\circ_{t_0}$, Proposition~\ref{RT:prop1}\,(b) applied to $X$ gives a miss in $X$ (under the
other rules: the certificate count). So $X=X^F$ event by event, and no follow-up of $X$ sent after $t_0$ is admitted
with its item at its first admission, nor, under (E) and (S), at any later one
(Proposition~\ref{RT:prop1}\,(d)).

\emph{The exit bound, Lemma~\ref{A:UI-LemEfminf}.} In Step~2 a waiting request that has been retracted is valued,
under (E) and (S), at the work of its last run, and under (G) at the larger of $c_{\min}$ and the work it owed at
its last retraction. No event lowers $V^F$: a retraction replaces the owed work by a value that is not smaller; a
later admission replaces that value by the work of the new run, which is not smaller, under (E) and (S) by
Proposition~\ref{RT:prop1}\,(d) and its proof, read in $X^F$ with the convention above (a run after a run admitted
without the item, or after a declared run, is admitted without it and has work $c^m_k$), under (G) by
(W$_{\rm re}$), which the rule obeys on every history, those of $X^F$ included; a refresh changes no value; the other
events are as printed, the first admission of a request sent after $t_0$ having work $c^m_k$ in $X^F$. Between events $V^F$ decreases at the
rate $\sigma^F$. Under (E) and (S) the new value is at least $c^h_k$, so $V^F$ at $t_0$ is at least the printed
$V(t_0)$; under (G) it is the $V(t_0)$ of the proposition. (W1) follows, (W3) is unchanged, and (W4) holds because a
run has work at most $c^m_k$. Steps~3 to~8 do not read the cache; Step~5 uses Lemma~\ref{A:UI-LemC}. Step~9 gives
$\outreq^F(S^-)\ge\max(\poolM/x_{\min},b')$ (resp.\ $\max(N_c,b')$) at every send after $t_0$, which is
$E^\circ_{t_0}$. Remark~\ref{A:UI-RemEinf} changes Steps~4, 5, 7 and~8(a) only, as printed.

\emph{Proposition~\ref{A:UI-St2}.} In Step~U1, turn~1 of an arrival of the window has first work $c^m_1$. Its value
at $t_1$ plus the service it received in the window is at least $c^m_1$: when it waits without having run, its
value is $c^m_1$; while it runs, its owed work plus the service of all its runs is at least $c^m_1$, because each
new work is at least the work owed before ((W$_{\rm re}$)); when it waits after a retraction, its value is at least
the work it owed; when it has completed, it has received at least $c^m_1$. A session present at $m$ that is
present and not running at $t_1$ is worth at least $c_{\min}$. Lemma~\ref{A:FM-LemDfm} and Steps~U2 and~U3 read as
written.

\emph{Corollary~\ref{A:UI-St3} and Proposition~\ref{A:UI-St4}.} In step~(3) of the proof of the corollary the
valuation is the one above; on $\mathcal B_{t_0}$ the first admission of a follow-up sent after $t_0$ is a miss, so
no event lowers the value. Lemma~\ref{A:FM-LemO} uses Lemmas~\ref{A:UI-LemC} and~\ref{A:FM-LemC0}. The proposition
is a change of units. Corollary~\ref{A:UI-St5ii} and the proof of clause (ii) of Theorem~\ref{thm:threshold} use
these statements as stated.
\end{proof}
Under re-entry at the head, the first part of Proposition~\ref{RT:prop2} holds with the work rule
$w-\omega\le w'\le c^m_k$ alone, with the same constants and with a retracted waiting request valued at the work it
owed (Theorem~\ref{PE:thm-up} of the paper; Sec.~\ref{PE:S-sec}), for Proposition~\ref{A:UI-St2},
Corollary~\ref{A:UI-St3} and part (a) of Proposition~\ref{A:UI-St4}, read for first admissions; part (b) of
Proposition~\ref{A:UI-St4} (the form under (K)) and a bound on the time to the trap are not derived under that
rule.

\paragraph{The lower side.}
For a run $\varrho$ of a request $(j,k)$, with work $w_\varrho$, and $0\le a\le a'$, let $m_\varrho(a,a']$ be its
miss-valued service in $(a,a']$, the integral of $\sigma_q\,c^m_k/w_\varrho$ over the part of $(a,a']$ in which the
run is in progress. A run is \emph{useful} if it does not end with a retraction. Let $U^m(a,a']$ be the sum of
$m_\varrho(a,a']$ over the useful runs and $D^m(a,a']$ the sum over the retracted runs; so
$\int_a^{a'}\sigmam=U^m(a,a']+D^m(a,a']$. Whether a run is useful is known only when it ends; $U^m$ is a quantity of
the path. Let $\tilde V^m_{\rm u}(a)$ be the sum of $c^m_k$ over the turns, not completed by $a$, of the sessions
present at $a$; it is at most $n(a)\Wmax$.

\textbf{(Sat$^m_{\rm u}$)} \emph{The lower bounds, for useful service.} There are $0<\muone\le\mub$, an integer
$b\ge1$ and $C_R\ge0$ such that on every path, for all $0\le a\le a'$, $U^m(a,a']$ is at least
$\muone\,|\{u\in(a,a']:\text{some request runs at }u\}|-C_R$ and at least
$\mub\,|\{u\in(a,a']:\text{some request runs at }u,\ \outreq(u)\ge b\}|-C_R$. Without retraction $U^m$ is the
integral of $\sigmam$, and (Sat$^m$-1) with (Sat$^m$-b) give (Sat$^m_{\rm u}$) with $C_R=0$. Unlike the hypotheses
of App.~\ref{app:model}, (Sat$^m_{\rm u}$) is not a condition on the state at each time, since whether a run is
useful depends on the future; it cannot be checked from the state, and the proofs below use it only path by path.

\begin{proposition}[The lower side with retraction\qstatus{RTLOW}{; }{}]\label{RT:prop3}
Take \modelK{} with retraction (either re-entry rule, any leave rule with (W$_{\rm re}$), no refresh).
\begin{enumerate}[label=(\alph*), ref=\thetheorem(\alph*), leftmargin=*, itemsep=1pt]
\item\label{RT:prop3-a} \emph{The lower side fails as printed.} There is a server that satisfies (C) per run, (R),
(I), (Hi) with $\muhi=1$, (Sat$^m$-1) with $\muone=1$ and (S$_*$) with $\mustar=1$, each at every instant of every
path, under which, for every $\lambda>0$ and from the empty state, no request ever completes. Then no session ever
leaves, the system is never empty after the first arrival, and no follow-up is ever sent: clauses (i)(a), (c) and
(d) of Theorem~\ref{thm:threshold} fail for every $\lambda<\lmiss$.
\item\label{RT:prop3-b} \emph{It holds for useful service.} Assume (K$_{\rm fm}$), (I), (C) per run,
(R$_{\rm loc}$) or (R) with (Hi), (Sat$^m_{\rm u}$) and $\lambda<\mub\lmiss$. Then clauses (a) to (e) of
Theorem~\ref{A:LF-Thm1} hold, in either mode, with the constants~\eqref{A:LF-const} in which $N_g\Wmax$ is replaced
by $N_g\Wmax+C_R$ in $s_g$ and $c^m_1$ by $c^m_1+C_R$ in $s'_g$ and $\delta_H$. Hence clauses (i)(a) to (e) of
Theorems~\ref{A:thm1p} and~\ref{thm:threshold} hold when (Sat$^m$-1) and the first half of (S$_*$) are read for
useful service: for every $\epsilon>0$ there are $b_\epsilon$ and $C_\epsilon$ with
$U^m(a,a']\ge(\mustar-\epsilon)\,|\{u\in(a,a']:\text{some request runs at }u,\ \outreq(u)\ge b_\epsilon\}|
-C_\epsilon$ for all $a\le a'$.
\item\label{RT:prop3-c} \emph{Two sufficient conditions.} If (Sat$^m$-1) and (Sat$^m$-b) hold as printed and
$D^m(a,a']\le\theta\int_a^{a'}\sigmam+C$ for all $a\le a'$, with constants $\theta\in[0,1)$ and $C\ge0$, then
(Sat$^m_{\rm u}$) holds with $(1-\theta)\muone$, $(1-\theta)\mub$ and $C_R=C$; so the lower side holds for
$\lambda<(1-\theta)\mub\lmiss$. If no request is retracted more than $\kappa$ times, the lower side holds for
$(1+\kappa)\lambda<\mub\lmiss$, with $(1+\kappa)c^m_k$ in place of $c^m_k$ in $\rhoK$, $\Wmax$ and $c^m_1$.
\end{enumerate}
The theorem after a change of rate, not printed in this version, was not checked with retraction.
\end{proposition}
\begin{proof}
\emph{(a)} Let the server admit the head at the first instant at which it fits, share the unit rate equally among
the running requests, and retract a run at the instant its received service reaches half its work, under either
re-entry rule and any leave rule. A run that is retracted has lasted at least $c_{\min}/2$, since no rate exceeds 1;
so the rule is that of Definition~\ref{RT:def} with $\varsigma=c_{\min}/2$. The rates and the candidate are
functions of the history. While a request runs the total rate is 1, so $\sigmam\ge\sigma=1$: (Hi), (Sat$^m$-1) and
(S$_*$) hold with the constants 1 and $b_\epsilon=b'_\epsilon=1$, and (I) holds. No run reaches its work, so no
request completes.

\emph{(b)} First, on every locally finite path, for $0\le a\le a'$,
\begin{equation}\label{RT:acc}
U^m(a,a']\ \le\ \tilde V^m_{\rm u}(a)+A^m(a,a'].
\end{equation}
A useful run in progress at an instant of $(a,a']$ is the last run of a request that is not completed by $a$ and
belongs to a session present at $a$ or arriving in $(a,a']$; a request has at most one useful run, and a run
receives service at most its work, hence miss-valued service at most $c^m_k$. Now go through App.~\ref{A:sub-A5}
and~\ref{A:sub-A6}; the construction and its tools are those of the proof of Proposition~\ref{RT:prop2}.
Theorem~\ref{A:LL-Thm1}: Step~2 uses (I), (H1), the admission rule and local finiteness, and reads as written;
Steps~3 and~4 become $\mub\,|A_1|\le U^m(0,t]+C_R\le\tilde V^m_{\rm u}(0)+A^m(0,t]+C_R$, by (Sat$^m_{\rm u}$)
and~\eqref{RT:acc}; so its (a) holds with $C_R$ added on the right, and its (b) as printed.
Theorems~\ref{A:LL-Thm2} and~\ref{A:LL-Thm3} and Lemmas~\ref{A:LF-Lem4}, \ref{A:LF-Lem5}, \ref{A:LF-Lem8}
and~\ref{A:LF-Lem9} use no rate, no work and no hit beyond clause (a). Lemma~\ref{A:LF-Lem10}: in Step~3 the instants
of $[\tau,\tau+s)$ at which some request runs have measure at most $(U^m(\tau,\tau+s]+C_R)/\muone\le
(N\Wmax+C_R)/\muone$, by (Sat$^m_{\rm u}$) and~\eqref{RT:acc} with no arrival in the window; the lemma holds with
$s=(N\Wmax+C_R)/\muone+N(K-1)(r+1)+1$. Lemma~\ref{A:LF-Lem11}, with $c^m_1+C_R$ in place of $c^m_1$ in $Q_2$,
$\delta_H(r_0)$ and the time bound: while $(\iota,1)$ is the only request, it runs at almost every instant until
it completes, by (I), and $U^m$ over that time is at most $c^m_1$; so it completes within $(c^m_1+C_R)/\muone$ of
its arrival, however often it is retracted. Its follow-up is then sent with $\mathcal R=\emptyset$ and is admitted
at once, with its item, by Proposition~\ref{RT:prop1}\,(a). The proof of clauses (c) to (e) reads as written with
these constants (a retraction, like every event other than an arrival, needs a present session), and so do the
proofs of App.~\ref{A:sub-A7} for clauses (i)(a) to (e).

\emph{(c)} $U^m=\int\sigmam-D^m\ge(1-\theta)\int\sigmam-C$, and $\int_a^{a'}\sigmam$ is at least $\muone$ (resp.\
$\mub$) times the measure of the set in (Sat$^m_{\rm u}$). If no request has more than $1+\kappa$ runs, then
$\int_a^{a'}\sigmam\le(1+\kappa)\big(\tilde V^m_{\rm u}(a)+A^m(a,a']\big)$, each run having miss-valued service at
most $c^m_k$; the printed proofs then hold with this bound in place of~\eqref{A:LL-eq31}
and~\eqref{A:LL-eqWorkInt}, that is, with every miss cost multiplied by $1+\kappa$.
\end{proof}

%% file: sections/lean/appC.tex
\providecommand{\supp}[1]{S.??}
\providecommand{\twin}[1]{}
\providecommand{\twinproved}[1]{}
\providecommand{\psref}[1]{\ifcsname r@#1\endcsname\ref{#1}\else\ref{#1}\fi}

\section{The all-hit network and a variant of the model}\label{app:life}

This appendix gives the setting and the product form that the time bounds of App.~\ref{app:time} use
(App.~\ref{PR:sec-set}) together with the first-miss lower bounds and the full product-form stationarity proof (partial and shared-prefix variants appear in App.~\ref{PP:sec}). One
miss is not the trap, and no upper bound of useful size on the time to the first miss or to the trap is proved in this
appendix; App.~\ref{BU:sec} bounds the latter after a large burst, with probability at least an explicit bound, for
servers of total rate at most one that obey (T9$^+$), and after the tests' burst only for the two classes of servers of
Theorem~\ref{BU:W-thm}, defined there.
Nothing in this appendix
is about an engine.
App.~\ref{app:time}, which follows, gives lower bounds on the time to absorption without a burst
(Sec.~\ref{sec5:time} states them in words).

\input{sections/lean/appLife}

%% file: sections/lean/appLife.tex
\providecommand{\supp}[1]{S.??}
\providecommand{\psref}[1]{\ifcsname r@#1\endcsname\ref{#1}\else\ref{#1}\fi}

\subsection{The all-hit network and its stationary law}
This setting is used in App.~\ref{app:time}.

\paragraph{Setting.}\label{PR:sec-set}
\begin{itemize}[leftmargin=*, itemsep=1pt]
\item[(S1)] \ModelK{} of Definition~\ref{A:modelK} with Poisson($\lambda$) fresh arrivals and no burst sessions; all
tool times, initial residuals included, i.i.d.\ $\mathrm{Exp}(\bar z)$; keep or free mode.
\item[(S2)] Sizes and works by turn index: $e_{j,k}=e_k$, $x_{j,k}=x_k$, $c^m_{j,k}=c^m_k$, $c^h_{j,k}=c^h_k$, and
$e_{k+1}-e_k\le g$. Write $c_1=c^m_1$ $(=c^h_1)$, $c_k=c^h_k$ for $k\ge2$, $c_{\min}=\min_kc_k$.
\item[(S3)] The server is unit-rate processor sharing: each of $n$ running requests is served at rate $1/n$. Admission
is greedy FCFS: the head is admitted at the first instant at which $\sum_{\rm running}e+e_{\rm head}\le\poolM$. No cap.
\item[(S4)] $\rhoh:=\lambda\sum_{k\le K}G_kc_k<1$ (all-hit work arrives at less than one unit per second).
\end{itemize}
$G_k=P(T\ge k)$, $\nu_k=\lambda G_{k+1}\bar z$ ($1\le k<K$), $\nu=\sum_k\nu_k$, $p_k=\lambda G_kc_k/\rhoh$.
$\tau_{\rm miss}$ is the admission time of the first follow-up that misses ($+\infty$ if none); it comes no earlier
than the $\tau_1$ of Sec.~\ref{SH:sec} (Lemma~\ref{SH:lem-id}).

\emph{Continuation coins.} No rule of the model uses a session's turn count $T$ before the completion of its turn $k$
except through $\mathbf 1\{T\ge k\}$ (in free mode the insertion at that completion uses only whether $k=T$). As $T$ is
independent of all other data (P5), the law of the path is unchanged if each session, at the completion of turn $k$,
continues with probability $G_{k+1}/G_k$ by an independent coin (induction over events); we use this version.

\emph{The all-hit network $Y$.} $Y$ is the same system with $\poolM=+\infty$ on the same driving data: every
request is admitted at its send, nothing is evicted, every follow-up hits and pays $c^h_k$, and the outstanding requests
share the unit rate. With continuation coins, $Y$ is an open network of one unit-rate processor-sharing station (class
$k$: a request of turn $k$, work $c_k$) and one infinite-server station (tool class $k$: a session in a tool call after
turn $k$, time $\mathrm{Exp}(\bar z)$); after class $k$ a customer goes to tool class $k$ with probability $G_{k+1}/G_k$
and leaves otherwise; after tool class $k$ it returns as class $k+1$. Its state (the classes and residual works at the
server, the tool-class counts) is a Markov process.

\emph{The product form (proved in App.~\ref{PF:sec}).}\label{PR:fact} Let $\pi$ be the law under which (a) the
number $J$ at the server has $\pi(J=j)=(1-\rhoh)\rhoh^j$, and given $J=j$ the $j$ customers carry i.i.d.\ (class,
residual) pairs, class $k$ with probability $p_k$ and residual $\mathrm{Uniform}(0,c_k)$ given class $k$; (b)
independently, the tool-class counts $I_k$ are independent Poisson($\nu_k$), and the residual tool times are i.i.d.\
$\mathrm{Exp}(\bar z)$. Then $Y$ started from $\pi$ is stationary. This needs $\rhoh<1$, which makes $\pi$ a probability
law. It is Corollary~\ref{PF:cor-A1}, proved in App.~\ref{PF:sec} (the classical form: \citet{zachary2007note}).
Write $\pi(\varnothing)=\pi(J=0,I\equiv0)=(1-\rhoh)
e^{-\nu}$.

\emph{The stationary hit state.} $Y$ starts from $\pi$. $X$, the system with pool \poolM, starts from the
state with the same sessions: the server customers running with their residual works and reservations $e_k$, the
sessions in tool calls with their items $x_k$ resident (recency order by label), no other idle item, and the same
residual tool times. On the event $F$ that this fits, $A^0_0+\sum_kI_kx_k\le\poolM$ with $A^0_0=\sum_{q\le J}e_{k_q}$, the
two agree except for the pool; on $F^c$ give $X$ any initial state and count it as a failure. This start is cleaner than
any state the process reaches by itself in keep mode, which always holds items of ended sessions.

%% file: sections/lean/unified_appD_ext.tex
\subsection{Time to the first follow-up miss}\label{app:firstmiss}

This appendix bounds from below the time $\tau_{\rm miss}$ at which the \emph{first} follow-up misses (its admission
time), in \modelK{} with Poisson arrivals, exponential tool times and no bursts. It proves a reduction to the hit phase
(Lemmas~\ref{D:LT-Lem01} to~\ref{D:LT-Lem03}\qstatus{LIFE0}{; }{}) and
Theorem~\ref{D:LT-ThmL2} (\status{LIFE2}) for the unit-rate processor-sharing server, with each session counted
at its own size. Theorem~\ref{D:LT-ThmL2} rests on a product form that is proved in App.~\ref{PF:sec}
(App.~\ref{D:LT-FactPF}, Corollary~\ref{PF:cor-A1}; the classical form: \citet{zachary2007note}). One miss is
not the trap. The trap needs a first miss, so the bounds also bound the time at which the trap can first show
(Corollary~\ref{D:LT-Cor52}); they say nothing about the time from the first miss to the trap, and no upper bound on
$\tau_{\rm miss}$ is proved.
App.~\ref{HR:sec-couple} writes out the coupling of the stationary all-hit start up to a fixed time, and
App.~\ref{OV:sec} treats blocked sends; neither bounds the time to the trap or the return of the hits after a cut.

\subsubsection{Setting, notation and the tools used}\label{D:LT-sec1}

\paragraph{Model and hypotheses.}
We work in \modelK{} as Definition~\ref{A:modelK} states it: (H1) $0<e_{\min}\le e_{j,1}\le\dots\le e_{j,T_j}\le
\Emax\le\poolM$, (H2) $0<x_{\min}\le x_{j,k}\le e_{j,k}$, $K<\infty$, FCFS admission without skipping, LRU eviction on
demand only, keep or free mode, and the construction by candidate events. Fresh sessions arrive by a Poisson process of
rate $\lambda>0$; the tool times $Z_{j,k}$ of all sessions, initial residuals included, are i.i.d.\ $\mathrm{Exp}(\bar
z)$; the five families of (P5) (Poisson epochs, turn counts, size vectors, tool times, the server's randomness $U$) are
mutually independent. \textbf{There are no burst sessions} in this appendix, and the initial state is finite and
deterministic unless said otherwise. Costs satisfy $0<c^h_k\le c^m_k$ and $c^h_1=c^m_1$. The filtration
$(\mathcal F_t)$ is generated by the arrival epochs $\le t$, the turn counts and size vectors of the sessions arrived by
$t$ (the initial ones at 0), $U$ and the path up to $t$. For a follow-up $(i,k+1)$, $X^{(i,k)}$ is the process built
from the same data with $Z_{i,k}$ replaced by $+\infty$, $(\mathcal F^{(i,k)}_t)$ its filtration, and $\mathcal
H_{i,k}=\mathcal F^{(i,k)}_{L_{i,k}}$: the history up to the completion of turn $k$ of $i$, without the length of the
tool call that starts there. $G_k=P(T\ge k)$; $\lmiss=1/\sum_kG_kc^m_k$; $\rhoh=\lambda E[c^m_1+\sum_{2\le k\le T}
c^h_k]$, the all-hit load.

\paragraph{Hit-valued quantities.}
For a session $j$, $W^h_j:=c^m_1+\sum_{k=2}^{T_j}c^h_k$; $W_h=E[W^h]$, so $\rhoh=\lambda W_h$;
$c_{\min}=\min_kc^h_k$. The hit-valued remaining work
$V^h(u)$ of the state $X(u)$ is the sum over the present sessions of: the work still owed to a running request; $c^h_k$
for a waiting follow-up $(j,k)$ and $c^m_1$ for a waiting turn~1; and $c^h_{k'}$ for every turn $k'$ not yet sent.

\paragraph{Notation.}
\begin{itemize}[leftmargin=*, itemsep=1pt]
\item A follow-up $r=(i,k+1)$ is \emph{in scope} if its previous completion $L=L_{i,k}$ is an event of the process at
a time $>0$. Its send is $S=L+Z_{i,k}$, its admission $A\ge S$, and $s_i=x_{i,k}$ is its own size.
\item $\tau_{\rm miss}=\inf\{A_r:\ r\text{ a follow-up that misses}\}$, with $\inf\varnothing=\infty$.
\item $n(L)$ is the number of present sessions in the event state just after the event $L$ (it counts $i$).
\item $N(a,b)$ is the number of Poisson arrivals in the open interval $(a,b)$, and $N(a,b]$ in the half-open one.
\item $q=\lambda\bar z/(1+\lambda\bar z)$ and $m^*=\lfloor\poolM/\Emax\rfloor$.
\item $G(u)$ is the event that no follow-up admitted at a time $\le u$ misses. For an in-scope $r$, $G_r$ is the event
that no follow-up admitted before the event $L_r$ (in the event order) misses; $G(L)$ for a completion $L$ means the
same.
\item For the initial state, $\mathrm{tool}(0)$ are the sessions in a tool call at time 0 and $\mathrm{wfu}(0)$ those
with a waiting follow-up at time 0. For $i$ in either set, $U_i$ is the total size of the idle items at time 0 that are
more recent than $i$'s item and belong to sessions not present at 0, and
\[m_i:=\Big\lfloor\frac{\poolM-U_i-s_i}{\Emax}\Big\rfloor-(n(0)-1).\]
\item For a tool-call index $c=(j,k)$, $L_c$ is its start (the completion of $(j,k)$), $\Gamma_c$ its end (the send of
$(j,k+1)$), $R_c(t)=\Gamma_c-t$ its residual at a time $t$ at which it is in progress and $R_c(t)=Z_c$ if it has not
started; $O_c(t)=\{\Gamma_c>t\}$. $\Pi_\tau$ is the configuration of Poisson epochs after $\tau$, shifted by $-\tau$ and
marked by the turn counts of their sessions; $\Pi$ is a Poisson($\lambda$) configuration with i.i.d.\ marks of the law
of $T$.
\end{itemize}

\paragraph{Tools.}
From App.~\ref{app:model} we use: the non-anticipation property (Lemma~\ref{A:ST-N}); the hit rule
(Lemma~\ref{A:ST-A1a}); local finiteness (Lemma~\ref{A:LL-FactLF}); completions in a window
(Lemma~\ref{A:UI-LemC}); finite replacement of tool times (Lemma~\ref{A:T1-LemG}); and the routine measurability facts
of Remark~\ref{A:G0}. Three further tools are stated and proved in App.~\ref{app:capproofs}: the
conditional laws of the arrivals and of one tool
time (Lemma~\ref{D:ST-A0p}), the memoryless residuals at stopping times (Lemma~\ref{D:T1-LemR}), and the hit certificate
from the previous completion (Lemma~\ref{D:ST-A2c}). Classical facts used: conditional H\"older's inequality, the
monotone class theorem, Fatou's lemma and dominated convergence; Theorem~\ref{D:LT-ThmL2} also uses the product form of
App.~\ref{D:LT-FactPF}, proved in App.~\ref{PF:sec} (the classical form: \citet{zachary2007note}).

For a follow-up $r=(i,k+1)$ as in Lemma~\ref{A:ST-A1}, let $\bar e_j$ be a bound $\bar e_j\ge e_q$ for every request $q$
of $j$ sent before $S$ (for example $\Emax$), $\mathrm{Alive}(L)$ the sessions $j\ne i$ present at $L$,
$\widehat{\mathrm{Alive}}(L)$ any superset of it, and $\mathrm{New}(L,S)$ the sessions arriving in $(L,S)$.

\subsubsection{The reduction to the hit phase}\label{D:LT-sec2}

\begin{lemma}[Sessions needed for a miss; almost surely]\label{D:LT-Lem01}
For any server obeying Definition~\ref{A:modelK}, in either mode, on every path on which no Poisson epoch falls at the
time of $L$ or of $S$ (almost surely): if an in-scope follow-up $r$ misses, then $n(L)+N(L,S)\ge m^*+1$.
\end{lemma}
\begin{proof}
Apply Lemma~\ref{D:ST-A2c} with $\widehat{\rm Alive}(L)$ the $n(L)-1$ sessions other than $i$ present just after $L$
and $\bar e_j=\Emax$: if $(n(L)-1)\Emax+N(L,S)\Emax+s_i\le\poolM$, then $r$ hits (with no bursts, $\mathrm{New}(L,S)$ is
the set of Poisson arrivals in $(L,S)$). Since $s_i=x_{i,k}\le\Emax$ by (H1), (H2), $n(L)+N(L,S)\le m^*$ implies that
the left side is at most $m^*\Emax\le\poolM$.
\end{proof}

\begin{lemma}[Initial follow-ups; pathwise]\label{D:LT-Lem02}
For any server obeying Definition~\ref{A:modelK}, in either mode:
(a) Let $i\in\mathrm{tool}(0)$ and let $r$ be the follow-up that ends its tool call, sent at $S=Z_{i,k_0}$. If $i$'s
item is resident at time 0 and $U_i+(n(0)-1+N(0,S])\Emax+s_i\le\poolM$, then $r$ hits.
(b) Let $i\in\mathrm{wfu}(0)$. If $i$'s item is resident at time 0 and $U_i+(n(0)-1)\Emax+s_i\le\poolM$, then $r$
hits.
\end{lemma}
\begin{proof}
(a) $r$ hits if and only if $i$'s item is resident just before $A$. Suppose it is evicted at the admission of a request
$q\ne r$ at an event $u\in[0,A)$. By LRU every idle item older than $i$'s is gone, and the eviction is needed:
\begin{equation}\label{D:LT-eq02}
\textstyle\sum_{p\ \rm running\ at\ u}e_p+e_q+\sum_{\mathcal I}x+s_i>\poolM,
\end{equation}
with $\mathcal I$ the idle items more recent than $i$'s.
A running request, or $q$, was admitted before $A$, so it precedes $r$ in the send order (FCFS; Step~1 of the proof of
Lemma~\ref{A:ST-A1}) and was sent before $S$; its session is present at 0 or arrives in $(0,S]$. An idle item more
recent than $i$'s is an initial item (of a session present at 0, or of an ended session, counted in $U_i$) or was
inserted at a completion, after 0, of a request admitted before $u$, hence sent before $S$, of a session present at 0
or arriving in $(0,S]$. As in the proof of Lemma~\ref{A:ST-A1a}, each session other than $i$ contributes at most one
term (one running request at most; no idle item while it runs; $q$'s own item is removed before eviction), of size at
most $\Emax$ by (H1), (H2); an ended session contributes only its initial item. So the left side
of~\eqref{D:LT-eq02} is at most $U_i+(n(0)-1+N(0,S])\Emax+s_i$, a contradiction. (b) The same, with ``sent before $S$''
replaced by ``sent before $r$'s send, which precedes time 0'': only sessions present at 0 contribute.
\end{proof}

\begin{lemma}[A union bound]\label{D:LT-Lem03}
Any server obeying Definition~\ref{A:modelK}, either mode, with the hypotheses of App.~\ref{D:LT-sec1} and an initial
state in which every running request has positive owed work. For every
$t\ge0$,
\begin{multline}\label{D:LT-eq03}
P(\tau_{\rm miss}\le t)\\
\le a_0+E\Big[\sum_{L}\mathbf 1\{L\le t\}\,\mathbf 1_{G(L)}\,q^{(m^*+1-n(L))^+}\Big],
\end{multline}
the sum over the completions $L$ of non-final turns at events at times $>0$, with
\begin{multline*}
a_0:=\sum_{i\in{\rm tool}(0)}\big[\mathbf 1\{\text{item not resident}\}\\
+\mathbf 1\{\text{resident}\}\,q^{(m_i+1)^+}\big]\\
+\sum_{i\in{\rm wfu}(0)}\mathbf 1\{\text{item not resident, or }m_i<0\}.
\end{multline*}
From the empty state $a_0=0$.
\end{lemma}
\begin{proof}
Let $r^*$ be the follow-up whose miss is the first (on $\{\tau_{\rm miss}\le t\}$ it exists, by
Lemma~\ref{A:LL-FactLF}). Either $r^*$ ends an initial tool call or waits at time 0, or it is in scope (there is no
completion at time 0, since initial running requests have positive owed work, so every follow-up not of the first two
kinds has its previous completion at a time $>0$). In the first
case, by Lemma~\ref{D:LT-Lem02}(a), a miss with the item resident needs $N(0,S]\ge m_i+1$; the residual $Z_{i,k_0}$ is
$\mathrm{Exp}(\bar z)$ and independent of the Poisson process ((P), (P5); (P) as in Definition~\ref{A:modelK}, items 1 to 3, with initial residuals i.i.d.\ of law $P_Z$), so $N(0,S]$ is geometric,
$P(N(0,S]\ge m)=q^m$ for integers $m\ge0$. In the second case Lemma~\ref{D:LT-Lem02}(b) is deterministic. In the third
case $G_{r^*}$ holds (every follow-up admitted before $A_{r^*}$, in particular before $L_{r^*}$, hits),
$L_{r^*}<A_{r^*}\le t$, $T_i\ge k+1$, and by Lemma~\ref{D:LT-Lem01} $N(L,S)\ge m^*+1-n(L)$. So
\begin{multline*}
P(\tau_{\rm miss}\le t)\le a_0+\sum_{r\ \rm in\ scope}P\big(L_r\le t,\ T_i\ge k+1,\\
G_r,\
N(L_r,S_r)\ge m^*+1-n(L_r)\big).
\end{multline*}
On $\{L_r<\infty\}$ the events $\{L_r\le t\}$, $\{T_i\ge k+1\}$, $G_r$ and the variable $n(L_r)$ are $\mathcal
H_{i,k}$-measurable: they are functions of the path up to the event $L$ and of $T_i$, which is revealed at $i$'s arrival
before $L$, and the path of $X$ up to $L$ equals that of $X^{(i,k)}$ by Lemma~\ref{A:ST-N}. Given $\mathcal H_{i,k}$,
the shifted epochs after $L$ are a Poisson($\lambda$) process and $Z_{i,k}$ is $\mathrm{Exp}(\bar z)$ and independent
of them (Lemma~\ref{D:ST-A0p}(i), (ii)), so the arrivals during the tool call are geometric:
$P(N(L,S)\ge m\mid\mathcal H_{i,k})=q^m$ for every $\mathcal H_{i,k}$-measurable integer $m\ge0$. Each term is
therefore $E[\mathbf 1\{L_r\le t,T_i\ge k+1\}\mathbf 1_{G_r}q^{(m^*+1-n(L_r))^+}]$. The in-scope follow-ups are
countably many (label, $k$), and monotone convergence turns the sum into the expectation of the sum over non-final
completions.
\end{proof}

Up to the first miss nothing about the pool enters the bound~\eqref{D:LT-eq03} except through $n(L)$: the bound is a
functional of the hit phase only, where the \emph{hit phase} means only that no follow-up has missed yet. Before the
first miss the process of a general server is \emph{not} the all-hit process: a request can wait for pool space with no
miss ($\sum e+e_{\rm head}>\poolM$), and the rates and a cap can differ. Lemma~\ref{D:LT-Lem03} is a union bound on the
real process $X$; it uses only $n(L)$ on $G_r$ and does not need $X$ to equal the all-hit process. What remains is a
tail bound for $n$ on the hit phase, uniform in time.

\subsubsection{Processor sharing, each session at its own size}\label{D:LT-sec4}

\paragraph{Setting.}
The setting of App.~\ref{D:LT-sec1} and, in addition:
\begin{itemize}[leftmargin=*, itemsep=1pt]
\item[(D)] sizes and costs depend on the turn index only: $e_{j,k}=e_k$, $x_{j,k}=x_k$, $c^m_{j,k}=c^m_k$,
$c^h_{j,k}=c^h_k$; and $e_{k+1}-e_k\le g$ for every $k$ (the calibrated model of App.~\ref{appC1:proxy} has
$e_k=x_k=2100+650(k-1)$ tokens and $g=650$);
\item[(PS)] the server is unit-rate processor sharing among the running requests (each of $n_{\rm run}$ running requests
is served at rate $1/n_{\rm run}$), and admission is greedy FCFS: the head is admitted at the first instant at which
$\sum_{\rm running}e+e_{\rm head}\le\poolM$; there is no running cap. This server obeys (W) (rate 1 whenever a request
runs) and (I);
\item $\rhoh<1$.
\end{itemize}

\paragraph{The all-hit network $Y$.}
$Y$ is \modelK{} under (PS) with $\poolM=+\infty$, on the same driving data: the admission test
$\sum_{\rm running}e+e_{\rm head}\le\poolM$ always holds, so every request is admitted at its send, no item is ever
evicted, every follow-up hits, and the outstanding requests share the unit rate. $Y$ is built by the same construction
by candidate events. The proofs of Lemma~\ref{A:ST-N}, Lemma~\ref{A:T1-LemG} and Lemma~\ref{D:T1-LemR} do not use
$\poolM<\infty$: they use the server and the pool only through the candidate rule, which is the same measurable function
of the event history for the processes compared, together with (P) and (P5); so they hold for $Y$ with the same proofs.
This is read from the structure of those proofs, which are not written out again for $Y$. Lemma~\ref{A:UI-LemC} is not
used for $Y$ (with $\poolM=+\infty$ there is no finite $R_{\max}$); local finiteness of $Y$ follows from (P), and
Lemma~\ref{D:LT-Lem43} bounds completions directly.

\begin{lemma}[A representation]\label{D:LT-Lem40}
The law of $Y$ (arrival times; for every session its successive server visits with turn indices, completion times and
tool times; its end) equals that of the network $Y^{\mathbb M}$ in which a session is not given $T$ at arrival and, at
the completion of its turn $k$, continues with probability $G_{k+1}/G_k$, independently of everything else.
\end{lemma}
\begin{proof}
Processor sharing does not use $T$: the path of $Y$ up to the completion of turn $k$ of session $i$ depends on $T_i$
only through $\mathbf 1\{T_i\ge k\}$, and $T_i$ is independent of all other data (P5), so given the history up to that
event, $P(T_i\ge k+1)=G_{k+1}/G_k$. The two processes are built event by event by the same rule with the same
conditional law of each continuation; induction over events.
\end{proof}

\paragraph{Starts drawn from $\pi$.} When $Y$ starts from the stationary all-hit state of Theorem~\ref{D:LT-ThmL2a},
write its initial state as $(s,\zeta)$: $\zeta$ is the vector of tool residuals of the sessions in tool calls, and $s$
is the rest (the server customers with their classes and residual works, the tool classes, and the initial turn
counts). Under $\pi$, $s$ is finite almost surely, and given $s$ the entries of $\zeta$ are i.i.d.\
$\mathrm{Exp}(\bar z)$ (App.~\ref{D:LT-FactPF}, part (ii) and the mapping sentence). The pair $(s,\zeta)$ is independent
of the other
driving data. So for each fixed $s$ the hypotheses of App.~\ref{D:LT-sec1} hold with the finite deterministic initial
state $s$ and with $\zeta$ as its initial tool times, and Lemma~\ref{D:T1-LemR} applies to $Y$ from $s$. Let
$\mathcal F^Y_t$ include $\sigma(s)$. For $A\in\mathcal F^Y_\tau$, the section of $A$ at $s$ lies in the corresponding
$\sigma$-algebra of the start $s$, because the path is a jointly measurable function of $s$ and the other data
(Lemma~\ref{A:T1-PathMeas}(a)).
In detail, write $\mathcal F^{(s)}_t$ for the filtration of App.~\ref{D:LT-sec1} for the start $s$. $\mathcal F^Y_t$ is
generated by $\sigma(s)$, by the path of $Y$ on $[0,t]$ (a jointly measurable function of $s$ and the other data) and by
the data revealed by $t$; a monotone-class argument on these generators shows that for each fixed $s$ the section of
every set of $\mathcal F^Y_t$ lies in $\mathcal F^{(s)}_t$. Hence the section $\tau(s,\cdot)$ is an
$(\mathcal F^{(s)}_t)$-stopping time, the sections of $\mathcal F^Y_\tau$ lie in $\mathcal F^{(s)}_{\tau(s,\cdot)}$, and
the same holds for the $\mathcal F_\tau$-measurable list of tool calls. Integrating~\eqref{D:T1-eqR} over the law of $s$ gives~\eqref{D:T1-eqR} for the random
start. Lemma~\ref{D:LT-Lem40} holds for this start with the same proof, since each initial $T_j$ has the law of $T$
given $T\ge k_j$. So every expectation below of a functional of the quantities listed there is the same for $Y$ and for
$Y^{\mathbb M}$.

\paragraph{The product form (proved in App.~\ref{PF:sec}).}\label{D:LT-FactPF}
Classes: a request of turn $k$ at the server is of class $k$, with work $c_1:=c^m_1$ and $c_k:=c^h_k$ ($k\ge2$); a
session in a tool call after turn $k$ is of tool class $k$ ($1\le k\le K-1$). The state of $Y^{\mathbb M}$ is the
multiset of (class, residual work) at the server and the vector of tool-class counts; it is a Markov process (tool times
exponential). Consider the distribution $\pi$ given by
(a) the number $J$ at the server is geometric, $\pi(J=j)=(1-\rhoh)\rhoh^j$, and given $J=j$ the $j$ customers carry
i.i.d.\ (class, residual) pairs, class $k$ with probability $p_k:=\lambda G_kc_k/\rhoh$ and residual
$\mathrm{Uniform}(0,c_k)$ given class $k$ (the equilibrium law of a deterministic work);
(b) independently, the tool-class counts $I_k$ are independent Poisson with means $\nu_k:=\lambda G_{k+1}\bar z$
($\nu=\sum_k\nu_k=\lambda\bar zE[T-1]$).
Then $\pi$ is stationary: started from $\pi$, $Y^{\mathbb M}$ is a stationary process. This is
Corollary~\ref{PF:cor-A1}, proved in Section~\ref{PF:sec} for deterministic works and tool times $\mathrm{Exp}(\bar z)$;
the classical form is the insensitivity theorem of \citet{zachary2007note}, which that proof does not use. The parts
used below are: (i) \emph{product form}: the law $\pi$ of the state is the product of the law of the
processor-sharing station in (a) and the independent Poisson tool-class counts in (b); (ii) \emph{residual works}: in
that law, given $J=j$, the $j$ customers at the processor-sharing station carry i.i.d.\ (class, residual) pairs with
class probabilities $p_k$ and residual $\mathrm{Uniform}(0,c_k)$ given class $k$, and the tool residuals are i.i.d.\
$\mathrm{Exp}(\bar z)$, independent of the rest; (iii) \emph{stationarity with the residual works in the state}: the
Markov process whose state contains the residual works is stationary when started from $\pi$. A fourth part,
(iv) \emph{insensitivity} (the law of $(J,\text{classes},I)$ depends on the work laws only through their means $c_k$),
is not covered by Corollary~\ref{PF:cor-A1} and is not used: Lemmas~\ref{D:LT-Lem43} and~\ref{D:LT-Lem44} use (i)
to (iii). \emph{Mapping.} The classes $P_k$ are the processor-sharing nodes of Theorem~\ref{PF:thm-A}(a), with the
deterministic works $c_k$; the tool classes $T_k$ are infinite-server nodes with stay law $\mathrm{Exp}(\bar z)$; the
routing is $p_{0P_1}=1$, $p_{P_kT_k}=G_{k+1}/G_k$, $p_{P_k0}=1-G_{k+1}/G_k$ ($G_{K+1}=0$), $p_{T_kP_{k+1}}=1$, so that
the traffic equations give $\rho_{P_k}=\lambda G_k$ and $\rho_{T_k}=\lambda G_{k+1}$, all positive, with
$\sum_k\rho_{P_k}c_k=\rhoh<1$. These are the hypotheses (N1) to (N3) and (O) of Section~\ref{PF:sec}. Dropping the
tool residuals is a projection of the stationary process, which gives (iii) for $Y^{\mathbb M}$. That the use of this
product form in Lemma~\ref{HR:lem-couple} needs
only (i) to (iii) is not proved here; that lemma keeps it as cited.

We write $\pi(\varnothing):=\pi(J=0,\ I\equiv0)=(1-\rhoh)e^{-\nu}$.

\paragraph{The certificate with own sizes.}
For an in-scope $r=(i,k+1)$ with $L$, $S$ as before, let $O(L)$ be the sessions other than $i$ with an outstanding request
just after $L$, $T(L)$ those in a tool call, $T_S(L)\subseteq T(L)$ those that send a request in $(L,S)$, and for $j\in
O(L)\cup T(L)$ let $k_j$ be the turn index of $j$'s outstanding request ($j\in O(L)$) or of its next request ($j\in
T(L)$). Define
\begin{multline*}
\Theta'_r:=\sum_{j\in O(L)}(e_{k_j}+g)+\sum_{j\in T_S(L)}e_{k_j}\\
+e_1N(L,S)+\frac{g\,Z_{i,k}}{c_{\min}}+x_{i,k},
\end{multline*}
and $\Theta_r$ the same with $T(L)$ in place of $T_S(L)$, so $\Theta'_r\le\Theta_r$.

\begin{lemma}[The hit certificate under (D)]\label{D:LT-Lem41}
For any server with $\sigma\le1$, either mode, under (D):
(a) on every path on which no Poisson epoch and no end of another tool call falls at the time of $L$ or of $S$ (almost
surely), if $\Theta'_r\le\poolM$, then $r$ hits;
(b) pathwise, for $i\in\mathrm{tool}(0)$ with its item resident and no idle item at time 0 of an ended session more recent than
$i$'s ($U_i=0$), with $S=Z_{i,k_0}$: if
$\Theta^0_i:=\sum_{j\in O(0)}(e_{k_j}+g)+\sum_{j\in T(0)\setminus\{i\}}e_{k_j}+e_1N(0,S]+gZ_{i,k_0}/c_{\min}+s_i\le
\poolM$, then $r$ hits.
\end{lemma}
\begin{proof}
(a) Let $J$, $q^*_j$, $D^+$ be as in Lemma~\ref{A:ST-A1}. A session $j\in J$ has a request sent before $S$ and not
completed before $L$. If that request was sent before $L$, it is outstanding just after $L$ ($j\ne i$ completes nothing
at $L$): $j\in O(L)$. If it was sent in $(L,S)$, $j$ was in a tool call just after $L$ ($j\in T_S(L)$), or outstanding
($j\in O(L)$), or arrived in $(L,S)$. So $J\subseteq O(L)\cup T_S(L)\cup\mathrm{New}(L,S)$. Sizes: let $d_j$ be the
number of completions of $j$ in $(L,S)$. For $j\in O(L)$ every send of $j$ in $(L,S)$ follows a completion of $j$ in
$(L,S)$; for $j\in T_S(L)$ the first send in $(L,S)$ has index $k_j$ and every later one follows a completion; for a new
session the first request is turn 1. So the index of $q^*_j$ is at most $k_j+d_j$ (resp.\ $1+d_j$), and by (D)
$e_{q^*_j}\le e_{k_j}+gd_j$ (resp.\ $e_1+gd_j$). The total $\sum_jd_j$ is at most the number of completions in $(L,S)$
of sessions other than $i$, which is at most $|O(L)|+Z_{i,k}/c_{\min}$: requests outstanding just after $L$ (at most
$|O(L)|$), and requests sent after $L$ that complete before $S$, each fully served (work $\ge c_{\min}$) in $(L,S)$,
where the total service is at most $S-L=Z_{i,k}$. Hence $D^++s_i\le\Theta'_r$, and Lemma~\ref{A:ST-A1a} gives a hit.
(b) The argument of Lemma~\ref{D:LT-Lem02}(a), with each contributing session counted at its own size: a session of
$T(0)$ that does not send before the eviction contributes at most its item $x_{k_j-1}\le e_{k_j}$; a session that sends,
or is in $O(0)$, or arrives in $(0,S]$, at most $e_{k_j}+gd_j$ (resp.\ $e_1+gd_j$), and $\sum_jd_j\le|O(0)|+S/c_{\min}$
as in (a); $U_i=0$.
\end{proof}

\paragraph{Bad events of $Y$.}
(B1) A send at a time $u$ (a turn 1 at an arrival, or a follow-up at a tool-call end) with
$\sum_{\text{outstanding requests of }Y\text{ just before }u}e+e_{\rm new}>\poolM$. (B2) A completion $L$ of a non-final
turn whose follow-up $r$ has $\Theta'_r(Y)>\poolM$, computed on the path of $Y$. (B0) For a start with sessions in tool
calls, a session $i\in\mathrm{tool}(0)$ with $\Theta^0_i(Y)>\poolM$.

\begin{lemma}[A coupling]\label{D:LT-Lem42}
Let $X$ (\modelK{} under (PS), pool $\poolM$) and $Y$ start from the empty state, or from states that agree except for
the pool (as in Theorem~\ref{D:LT-ThmL2}(a)), on the same driving data.
On the event that $Y$ has no bad event at a time $\le t$ (B0 included), outside the null set of
Lemma~\ref{D:LT-Lem41}(a), $X$ has no miss at a time $\le t$. Hence $P(\tau_{\rm miss}\le t)\le P(\text{a bad event of
}Y\text{ at a time}\le t)\le E[\#\text{bad events of }Y\text{ in }[0,t]]$.
\end{lemma}
\begin{proof}
Induction over the events of $Y$: suppose the first $n$ events of $X$ and $Y$ agree, the queue of $X$ is empty after
each, and every follow-up admitted so far in $X$ hit. Then the running set of $X$ is the outstanding set of $Y$ with the
same works (hits: $c^h_k$; turn 1: $c^m_1$), so both have the same processor-sharing rates, the same next completion,
the same tool calls in progress and the same next arrival; the next event is the same (the tie rule is the same). If it
is a send of a request $q$ at $u$, $Y$ admits $q$ at once; $X$, whose queue is empty, admits it at once if and only if
$\sum_{\rm running}e+e_q\le\poolM$, and its running set is $Y$'s outstanding set: this fails only at a (B1) event. If
$q$ is an in-scope follow-up $r$, then $\Theta'_r(X)=\Theta'_r(Y)$, because $\Theta'_r$ is a function of the path up to
$S^-$, of $Z_{i,k}$ and of the arrivals in $(L,S)$, on which the processes agree; if no (B2) event occurred at $L_r$,
Lemma~\ref{D:LT-Lem41}(a) gives a hit in $X$. Likewise for a follow-up ending an initial tool call, with
Lemma~\ref{D:LT-Lem41}(b) and (B0). So the first admission of $X$ that is not immediate or not a hit is preceded by, or
is, a bad event of $Y$ at a time no later than its own: (B1) at its send, or (B2) at $L_r<S_r$, or (B0).
\end{proof}

\begin{lemma}[Rates in the stationary all-hit network]\label{D:LT-Lem43}
Let $Y^{\mathbb M}$ start from $\pi$. Consider transitions of three types: (i) arrivals, rate $\lambda_{(\rm i)}=
\lambda$; (ii) completions of class $k$ ($1\le k\le K$), rate $\lambda G_k$; (iii) ends of tool calls of tool class $k$
($1\le k\le K-1$), rate $\lambda G_{k+1}$. For every type and every bounded measurable $\psi\ge0$ of the configuration
of the other sessions (classes at the server, tool-class counts; it is the same just before and just after the
transition),
\begin{equation}\label{D:LT-eq43}
E\Big[\sum_{\mathcal T(0,t]}\psi(\text{others})\Big]=t\,\lambda_{\rm type}\,E_\pi[\psi],
\end{equation}
where $\mathcal T(0,t]$ is the set of transitions of the type at times in $(0,t]$.
\end{lemma}
\begin{proof}
\emph{Type (ii)}; types (i) and (iii) are the same computation, with the main terms named at the end. Let
$\Xi(\varepsilon)$ be the left side for $t=\varepsilon\in(0,c_{\min})$. Stationarity gives the same value on every
window $(s,s+\varepsilon]$, so the left side for $t=n\varepsilon$ is $n\Xi(\varepsilon)$; it suffices to show
$\Xi(\varepsilon)=\varepsilon\lambda G_kE_\pi\psi+O(\varepsilon^2)$. At time 0 let $r_q$ be the residual works at the
server, $K_\varepsilon=\#\{q:\ r_q\le\varepsilon\}$, and $\tilde n:=\sum_{q\ \rm class\ k}\mathbf 1\{Jr_q\le
\varepsilon\}\psi(\text{others of }q)$.
(1) A completion in $(0,\varepsilon]$ is by a customer present at time 0 with $r_q\le\varepsilon$ (rate $\le1$;
requests sent later need work $\ge c_{\min}>\varepsilon$).
(2) On $\mathcal A=\{K_\varepsilon\le1,\ \text{no send in }(0,\varepsilon]\}$ the rate of each customer is $1/J$ until
the first completion, nothing else happens, and the number of class-$k$ completions weighted by $\psi$ equals $\tilde n$.
Off $\mathcal A$ both counts are at most $\|\psi\|K_\varepsilon$.
(3) Under $\pi$, given $J=j$, the class-$k$ customer $q$ has $P(jr_q\le\varepsilon)=\varepsilon/(jc_k)$ independently
of the others, so
\begin{align*}
E_\pi\tilde n&=\sum_{j\ge1}\pi(J=j)\,j\,p_k\frac\varepsilon{jc_k}E[\psi\mid J-1=j-1]\\
&=\varepsilon\frac{\lambda G_k}{\rhoh}\sum_{j\ge1}(1-\rhoh)\rhoh^jE[\psi\mid j-1]=\varepsilon\lambda G_kE_\pi\psi.
\end{align*}
(4) $|\Xi(\varepsilon)-E\tilde n|\le2\|\psi\|E[K_\varepsilon\mathbf 1_{\mathcal A^c}]\le2\|\psi\|\big(E[K_\varepsilon
(K_\varepsilon-1)]+E[K_\varepsilon(N(0,\varepsilon]+\#\text{tool ends in }(0,\varepsilon])]\big)$. Given $J$,
$K_\varepsilon$ is a sum of $J$ independent indicators of probability $\le\varepsilon/c_{\min}$, so
$E[K_\varepsilon(K_\varepsilon-1)]\le E_\pi[J^2]\varepsilon^2/c_{\min}^2$. Given the state at time 0 (which contains the
residual works), the arrivals in $(0,\varepsilon]$ have mean $\lambda\varepsilon$ (arrivals of $Y^{\mathbb M}$ are
Poisson($\lambda$), independent of the state), each tool call in progress at 0 ends in $(0,\varepsilon]$ with
probability $\le\varepsilon/\bar z$ (in $Y^{\mathbb M}$ a tool call in progress ends at rate $1/\bar z$, whatever its
past), and each tool call started in $(0,\varepsilon]$ (at most $K_\varepsilon$) ends there with probability
$\le\varepsilon/\bar z$ (in $Y^{\mathbb M}$ a tool call in progress ends at rate $1/\bar z$, whatever its past). With $E_\pi[K_\varepsilon]\le E_\pi[J]\varepsilon/c_{\min}$,
$E_\pi[K^2_\varepsilon]\le E_\pi[J]\varepsilon/c_{\min}+E_\pi[J^2]\varepsilon^2/c_{\min}^2$ and the independence of the
server and tool parts under $\pi$, the error is $O(\varepsilon^2)$ with a constant in $E_\pi J$, $E_\pi J^2$, $E_\pi I$,
all finite.
\emph{Types (i), (iii).} The main terms are $\lambda\varepsilon E_\pi\psi$ (the first arrival after 0 is independent of
$\mathcal F_0$) and $E_\pi[I_k(1-e^{-\varepsilon/\bar z})\psi(\text{others})]=(1-e^{-\varepsilon/\bar z})\nu_k
E_\pi\psi$ (Poisson: $E[I_kf(I_k-1)]=\nu_kE[f(I_k)]$), which is $\varepsilon\lambda G_{k+1}E_\pi\psi+O(\varepsilon^2)$;
the error terms are bounded as above.
\end{proof}
Lemma~\ref{D:LT-Lem43} is the arrival theorem for this network, derived here from the product form
(App.~\ref{D:LT-FactPF}, proved in App.~\ref{PF:sec}) at deterministic times; it is not cited.

\paragraph{The rate $\beta$.}
Let, independently: $A=\sum_{q=1}^J(e_{k_q}+g)$ and $A^0=\sum_{q=1}^Je_{k_q}$ over the customers at the server under
$\pi$ ($k_q$ the class of $q$); $Z\sim\mathrm{Exp}(\bar z)$; given $Z=z$, $B(z)$ the compound Poisson sum of $e_{k+1}$
over independent Poisson$(\nu_k(1-e^{-z/\bar z}))$ tool-class-$k$ sessions, and $C(z)=e_1\,\mathrm{Poisson}(\lambda z)$.
Put
\begin{gather*}
\Theta'_k:=A+B(Z)+C(Z)+gZ/c_{\min}+x_k,\\
\beta_2:=\lambda\sum_{k=1}^{K-1}G_{k+1}\,P(\Theta'_k>\poolM),\\
\beta_1:=\lambda P(A^0+e_1>\poolM)\\
+\lambda\sum_{k=1}^{K-1}G_{k+1}P(A^0+e_{k+1}>\poolM),\\
\beta:=\beta_1+\beta_2,
\end{gather*}
and let $\beta_2^u$ and $\Theta^u_k$ be the same with $B(Z)$ replaced by the unthinned tool part (Poisson($\nu_k$)
counts), and $p_F:=P(A^0+\sum_kI_kx_k>\poolM)$.

\begin{lemma}\label{D:LT-Lem44}
For $Y$ started from $\pi$: $E[\#(\mathrm B2)\text{ in }(0,t]]=\beta_2t$, $E[\#(\mathrm B1)\text{ in }(0,t]]=\beta_1t$,
and $E[\#(\mathrm B0)]=\bar z\beta_2^u$.
\end{lemma}
\begin{proof}
(B2): for a fixed $(i,k)$, $L=L_{i,k}$ is a stopping time of $Y$. By Lemma~\ref{D:T1-LemR} at $L$ (for the random
start, by the paragraph on starts drawn from $\pi$) with the
$\mathcal F_L$-measurable list of tool calls in progress (that of $i$, which starts at $L$, and those of $T(L)$), given
$\mathcal F_L$ the residuals are i.i.d.\ $\mathrm{Exp}(\bar z)$ and independent of the shifted Poisson process. $j\in
T(L)$ sends before $S$ if and only if its residual is below $Z_{i,k}$. So on a class-$k$ non-final completion,
$P(\Theta'_r>\poolM\mid\mathcal F_L)=\psi_k(\text{others})$, where $\psi_k$ is the probability over independent
residuals, $Z$ and arrivals. Sum over $(i,k)$; by Lemma~\ref{D:LT-Lem40} the continuation at a class-$k$ completion has
probability $G_{k+1}/G_k$ independently of the others; Lemma~\ref{D:LT-Lem43} (type (ii)), which applies to $Y$ by
Lemma~\ref{D:LT-Lem40}, gives $\lambda G_kt\cdot
(G_{k+1}/G_k)E_\pi\psi_k$. Under $\pi$ the others' server part is $A$ (with the $+g$ of $|O(L)|$) and, given $Z=z$, the
tool sessions with residual below $z$ are an independent thinning of the Poisson tool counts, which is $B(z)$; so
$E_\pi\psi_k=P(\Theta'_k>\poolM)$. (B1): Lemma~\ref{D:LT-Lem43}, types (i) and (iii), with $\psi=\mathbf 1\{A^0+e_{\rm
new}>\poolM\}$, the outstanding requests being the server customers. (B0): at time 0, for $i\in\mathrm{tool}(0)$ of
class $k$, the residual of $i$ and the arrivals are independent of $\mathcal F_0$, and $E_\pi[\sum_{i\ \rm class\
k}\psi(\text{others})]=\nu_kE_\pi\psi$ (Poisson); $\sum_k\nu_kP(\Theta^u_k>\poolM)=\bar z\beta^u_2$.
\end{proof}

\begin{theorem}[Time to the first miss under processor sharing; \status{LIFE2}; the classical form:
\citealp{zachary2007note}]\label{D:LT-ThmL2}
Assume the setting of this sub-section and the product form (App.~\ref{D:LT-FactPF}).
\begin{enumerate}[label=(\alph*), ref=\ref*{D:LT-ThmL2}(\alph*), leftmargin=*, itemsep=1pt]
\item\label{D:LT-ThmL2a} \emph{Stationary all-hit start.} Let $Y$ start from $\pi$ and let $X$ start from the state with
the same sessions: the server customers running with their residual works and reservations $e_{k}$, the sessions in
tool calls with their items $x$ resident (recency order by label), and no other idle item. (On the event $F^c$ that this
does not fit, $\sum e+\sum x>\poolM$, give $X$ any initial state; it is counted as failure.) \emph{Turn counts of the
initial sessions}: each initial session $j$ (at the server with turn index $k_j$, or in a tool call before its turn
$k_j$) is given a turn count $T_j$ drawn independently, with the law of $T$ given $T\ge k_j$ (equivalently, its
continuations are the continuation coins of $Y^{\mathbb M}$, Lemma~\ref{D:LT-Lem40}), the same $T_j$ in $X$ and in $Y$;
so $X$ obeys (P) and (P5). The random initial state (with these turn counts and the residual works and tool times) is
independent of the other driving data. This start is called the \emph{stationary all-hit state}. Then for every $t\ge0$
\[P(\tau_{\rm miss}\le t)\le a_\pi+\beta t,\qquad a_\pi:=p_F+\bar z\beta_2^u,\]
and, when $a_\pi<1$, $E[\tau_{\rm miss}]\ge(1-a_\pi)^2/(2\beta)$.
\item\label{D:LT-ThmL2b} \emph{Empty start.} From the empty state, $P(\tau_{\rm miss}\le t)\le\beta t/\pi(\varnothing)$
and $E[\tau_{\rm miss}]\ge\pi(\varnothing)/(2\beta)$, with $\pi(\varnothing)=(1-\rhoh)e^{-\nu}$.
\end{enumerate}
\end{theorem}
\begin{proof}
(a) On $F$, $X$ and $Y$ agree except for the pool, and Lemma~\ref{D:LT-Lem42} gives
$P(\tau_{\rm miss}\le t)\le P(F^c)+E[\#\mathrm{B0}]+E[\#\mathrm{B1}+\#\mathrm{B2}\text{ in }(0,t]]$; apply
Lemma~\ref{D:LT-Lem44}. The tool residuals at time 0 under $\pi$ are i.i.d.\ $\mathrm{Exp}(\bar z)$ and independent of
the rest, as (P) requires of initial residuals; the initial state is random and independent of the other driving data,
and Lemma~\ref{D:LT-Lem42} holds on every path outside the null set of Lemma~\ref{D:LT-Lem41}(a). (b) $Y$ from $\pi$ is the $\pi$-mixture of $Y$ from fixed states (Markov),
and the count of (B1), (B2) events is non-negative, so $E_\pi[\#]\ge\pi(\varnothing)E_\varnothing[\#]$; apply
Lemma~\ref{D:LT-Lem42} from the empty state (no B0). The expected times follow from
Corollary~\ref{D:LT-Cor51}.
\end{proof}

\begin{remark}[Other starts]\label{D:LT-Rem41}
From any state $\xi$ with no request outstanding and given tool-class counts, items resident and no idle item of an
ended session ($U_i=0$ for every $i$), with turn counts drawn as in Theorem~\ref{D:LT-ThmL2a}, the
proof of (b) gives $P_\xi(\tau_{\rm miss}\le t)\le a_\xi+\beta t/\pi(\xi)$, $\pi(\xi)=(1-\rhoh)\prod_ke^{-\nu_k}
\nu_k^{n_k}/n_k!$, with $a_\xi$ the B0 term of $\xi$. A general initial state is not covered.
\end{remark}

\subsubsection{Two corollaries}\label{D:LT-sec5}

\begin{corollary}[The expected time]\label{D:LT-Cor51}
If $P(\tau\le t)\le a+ct$ for all $t\ge0$ with $a<1$ and $c>0$, then $E[\tau]\ge(1-a)^2/(2c)$ and
$P(\tau\le(1-a)/(2c))\le(1+a)/2$.
\end{corollary}
\begin{proof}
$E\tau=\int_0^\infty P(\tau>t)dt\ge\int_0^{(1-a)/c}(1-a-ct)dt$.
\end{proof}

\begin{corollary}[The trap]\label{D:LT-Cor52}
Let $\tau_T=\inf\{t:\ \text{the path is trapped from }t\}$ (as in App.~\ref{A:sec-model}: no follow-up sent at a time
$>t$ is admitted with a hit; a follow-up that is never admitted is not a hit) and $A_T$ the
admission time of the first follow-up sent after $\tau_T$. On $\{A_T<\infty\}$, $A_T\ge\tau_{\rm miss}$. Hence every
bound on $P(\tau_{\rm miss}\le t)$ above is a bound on $P(A_T\le t)$, and $E[A_T]\ge E[\tau_{\rm miss}]$.
\end{corollary}
\begin{proof}
The path is trapped from $\tau_T$ itself (if it is trapped from every $t>\tau_T$, every follow-up sent after $\tau_T$ is
sent after some such $t$), so that follow-up misses, at $A_T$.
\end{proof}
Under the hypotheses of Theorem~\ref{thm:threshold-full}(ii) in keep mode ($\lambda>\mustar\lmiss$), $\tau_T<\infty$
almost surely, by its part (ii)(a). $\tau_T$ itself, the send time of the last hit, can be
earlier than $\tau_{\rm miss}$ and is not bounded here. The bounds are on the first miss: they bound when the trap can
first show, not the time from the first miss to the trap.

\subsubsection{The coupling with the all-hit network up to a fixed time}\label{HR:sec-couple}

\begin{lemma}[The coupling up to a fixed time]\label{HR:lem-couple}
Assume the setting of App.~\ref{D:LT-sec4}, either retention mode, and the cited product form (App.~\ref{D:LT-FactPF}).
Let $Y$ start from $\pi$ and $X$ from the stationary all-hit state, coupled as in Theorem~\ref{D:LT-ThmL2a} (on the event
$F^c$ of that theorem $X$ has any initial state), and let $a_\pi$ and $\beta$ be those of Theorem~\ref{D:LT-ThmL2}. Fix
$t\ge0$, and let $\mathcal G_t$ be the event that $F$ holds, $Y$ has no (B0) event, and $Y$ has no (B1) or (B2) event at
a time in $(0,t]$. Then $P(\mathcal G_t^c)\le a_\pi+\beta t$, and almost surely on $\mathcal G_t$: at every $u\le t$ the
state $X(u)$ has no waiting request and the same outstanding requests as $Y(u)$, so $\outreq(u)=J(u)$; every request
sent by $Y$ at a time $\le t$ is admitted by $X$ at that time; every admission of $X$ at a time $\le t$ is of this form;
and every follow-up admitted by $X$ at a time $\le t$ hits.
\end{lemma}

\begin{proof}
Under $\pi$ almost surely no event of $Y$ falls at time~0 (residual works
and tool residuals are positive), so Lemma~\ref{D:LT-Lem44} and the union bound give $P(\mathcal G_t^c)\le p_F+\bar
z\beta^u_2+\beta t=a_\pi+\beta t$. Let $\mathcal N$ be the union of four null sets: that of Lemma~\ref{D:LT-Lem41}(a);
the event that $Y$ has infinitely many events in $[0,t]$ (App.~\ref{D:LT-sec4}); the event that $Y$ has an event at
time~0 (null by the sentence above); and the event that a send of $Y$ falls at
the time of an event of $Y$ other than the admission of the request it sends. The last is null: after each event of $Y$ (a
stopping time) the next candidate completion is a function of the past, while the next Poisson epoch and the residuals of
the tool calls in progress are, given the past, independent with continuous laws (Lemma~\ref{D:T1-LemR}, for the start
drawn from $\pi$ by the paragraph on such starts in App.~\ref{D:LT-sec4}), and there are countably many events.

Fix a path in $\mathcal G_t\setminus\mathcal N$. We show by induction on $n$ the claim $(I_n)$: if the $n$-th event of
$Y$ is at a time $\le t$, then the first $n$ events of $X$ and $Y$ are the same (time, kind, session and request; $X$
also records evictions), every follow-up admitted by $X$ among them hits, and after the $n$-th event $X$ and $Y$ have the
same running requests with the same owed works, the same sessions in tool calls with the same tool-call ends, the same
next Poisson epoch, and the same waiting requests: none, or only the request sent at the $n$-th event if that event is a
send. $(I_0)$: on $F$ the initial states agree except for the pool (Theorem~\ref{D:LT-ThmL2a}: the same server customers
with the same residual works, the same tool calls with the same residuals and turn counts, no waiting request).

Assume $(I_n)$, and let the $(n+1)$-th event of $Y$ be at a time $\le t$. If the $n$-th event is not a send, nothing
waits in either process, so neither has a candidate admission; under (PS) the candidate completion depends only on the
running requests and their owed works, which agree, and the next arrival and the next tool-call end agree; the same fixed
order breaks ties, so the $(n+1)$-th events agree, and the claim passes to $n+1$ (a completion of $(j,k)$ with $k<T_j$
starts the same tool call $Z_{j,k}$ in both; an arrival sends the same turn~1). If the $n$-th event is the send of a
request $q$ at time $u$, then in $Y$ the candidate is the admission of $q$ at $u$, and off $\mathcal N$ no other event
falls at $u$. In $X$, $q$ is the head; the requests running in $X$ are those outstanding in $Y$ just before $u$, so
$\sum_{\rm running}e+e_q\le\poolM$ unless a (B1) event occurs at $u$, which it does not; so greedy admission admits $q$
at $u$ in $X$ too, and the $(n+1)$-th events agree. If $q$ is a turn~1 it misses in both (Definition~\ref{A:modelK}). If
$q=r$ is a follow-up whose previous completion $L$ is an event at a time $>0$, then $\Theta'_r$, a function of the path
up to the send, of $Z_{i,k}$ and of the arrivals in $(L,S)$, is the same in $X$ and in $Y$; no (B2) event occurs at
$L\le t$, so $\Theta'_r\le\poolM$, and Lemma~\ref{D:LT-Lem41}(a), applied to $X$ off its null set, gives a hit. If $q$
ends a tool call in progress at time~0, then on $F$ its session's item is resident at time~0 and no idle item of an ended
session exists ($U_i=0$), $\Theta^0_i$ is the same in $X$ and $Y$, no (B0) event occurs, and Lemma~\ref{D:LT-Lem41}(b)
gives a hit. After the admission nothing waits in either process, and $(I_{n+1})$ holds. (The stationary all-hit state
has no waiting request and no other follow-up, so these cases are exhaustive.) This is the induction of the proof of
Lemma~\ref{D:LT-Lem42}, written out with the waiting sets.

Consequences on this path. Let the last event of $Y$ at a time $\le t$ be the $n$-th; it is not a send, since a send is
followed by its admission at the same time. By $(I_n)$ and the case of a non-send above, the next event of $X$ is that of
$Y$, at a time $>t$. So at every $u\le t$ the state $X(u)$, which contains all events at times $\le u$, has no waiting
request and the same outstanding requests as $Y(u)$; hence $\outreq(u)=J(u)$, the number of requests at the server of
$Y$. Every request sent by $Y$ at a time $\le t$ is admitted by $X$ at that time, every admission of $X$ at a time $\le t$
is of this form, and every follow-up admitted by $X$ at a time $\le t$ hits.
\end{proof}

\subsubsection{Blocked sends}\label{OV:sec}

Theorem~\ref{D:LT-ThmL2} bounds from below the time to the first miss. This sub-section proves an almost-sure fact
about blocked sends, the event that every backlog needs (Lemma~\ref{OV:lem-order}). The only lower bounds here on the time to the first blocked send are
the first-miss bounds of Theorem~\ref{D:LT-ThmL2} again, and no lower bound on the time to the trap is proved.

\paragraph{Setting and the times compared.} The setting is that of App.~\ref{D:LT-sec4}: \modelK{} with Poisson
arrivals, exponential tool times, no bursts, (D), the unit-rate processor-sharing server with greedy FCFS admission (PS),
and $\rhoh<1$; $Y$ is the all-hit network on the same driving data, and (B1), (B2), $\beta_1$, $\beta$, $a_\pi$ and
$\pi(\varnothing)$ are as there and in Theorem~\ref{D:LT-ThmL2}. A send of a request $q$ of $X$ is \emph{blocked} if,
in the event state just before it, some request waits or $\sum_{\rm running}e+e_q>\poolM$. A send that is not blocked
is admitted at its own time: $q$ becomes the head of an empty queue and fits, greedy admission admits the head at the
first instant at which it fits, and the other events at that time can only join the queue behind $q$ or end running
requests. So a request that waits at a time $u$ (in $X(u)$) either waits in the initial state or was sent at a blocked
send at a time $\le u$. This uses only (PS). Three times are compared:
\begin{itemize}[leftmargin=*, itemsep=1pt]
\item $\tau^Y_{\rm ov}$: the first time $>0$ at which $Y$ has a (B1) event (a request is sent while the outstanding
context of $Y$, the sum of $e$ over the requests at its server, plus the new reservation exceeds $\poolM$);
\item $\tau_{\rm blk}$: the first blocked send of $X$ (\modelK{} under (PS), pool $\poolM$);
\item $\tau_{\rm bl}(b)$, for an integer $b\ge1$: the first time at which at least $b$ requests of $X$ wait.
\end{itemize}

\begin{lemma}[A backlog needs a blocked send, and the first blocked send needs an overflow of $Y$ or an earlier miss;
almost surely]\label{OV:lem-order}
Let $X$ and $Y$ start from the empty state, or from the stationary all-hit state of Theorem~\ref{D:LT-ThmL2a} on the
event $F$ of that theorem, on the same driving data. Then almost surely, $\tau_{\rm bl}(b)\ge\tau_{\rm blk}$ for every
$b\ge1$, and $\tau_{\rm blk}\ge\min(\tau_{\rm miss},\tau^Y_{\rm ov})$; on $\{\tau^Y_{\rm ov}<\tau_{\rm miss}\}$,
$\tau_{\rm blk}=\tau^Y_{\rm ov}$.
\end{lemma}
\begin{proof}
Neither start has a waiting request, and a request that waits at $u$ was sent at a blocked send at a time $\le u$; this
gives the first claim. For the others, let $\mathcal N_0$ be the union of the event that $Y$ has infinitely many events
in a bounded interval, the event that $Y$ has an event at time~0, and the event that a send of $Y$ falls at the time of
an event of $Y$ other than the admission of the request it sends. Each is null under Poisson arrivals and exponential
tool times, by the arguments of the proof of Lemma~\ref{HR:lem-couple} (from empty, no session is present
at time~0 and a Poisson epoch at~0 has probability zero). Fix a path off $\mathcal N_0$, on $F$ for the stationary start.
We run the induction $(I_n)$ of that proof on the events of $Y$, stopped at the first (B1) event of $Y$ or the first
follow-up of $X$ that misses instead of being run on the event $\mathcal G_t$ there. The claim is: while every follow-up of $X$ admitted
so far hit and no send of $X$ so far was blocked, the first $n$ events of $X$ and $Y$ are the same, and after the $n$-th
event $X$ and $Y$ have the same running requests with the same owed works, the same tool calls with the same ends, the
same next Poisson epoch, and the same waiting requests: none, or only the request sent at the $n$-th event if that event
is a send. At the start this holds (nothing waits; on $F$ the initial states agree except for the pool). If the $n$-th
event is not a send, nothing waits in either process, the candidate completion under (PS) depends only on the running
requests and their owed works, and the next arrival and the next end of a tool call agree, so the next events agree (as
in that proof). If the next event is the send of a request $q$ at time $u$, then just before it nothing waits in $X$,
and off $\mathcal N_0$ no other event of $Y$, hence none of the common candidate events of $X$, falls at $u$. So the send
of $q$ is blocked in $X$ exactly when $\sum_{\rm running}e+e_q>\poolM$, that is, exactly when it is a (B1) event of $Y$.
If it is not blocked, greedy admission admits $q$ at $u$ in $X$, which is also the next event of $Y$; if $q$ is a
turn~1 it misses in both, as Definition~\ref{A:modelK} counts it, and if $q$ is a follow-up it hits in $X$, with the
same work as in $Y$, or its admission is $\tau_{\rm miss}$. So the claim passes on until the first (B1) event of $Y$,
which is then $\tau_{\rm blk}$, or the first follow-up of $X$ that misses, whichever comes first in the event order. Hence no send of $X$
before $\min(\tau_{\rm miss},\tau^Y_{\rm ov})$ is blocked, and if $\tau^Y_{\rm ov}<\tau_{\rm miss}$ the first blocked
send is the (B1) send of $Y$ at $\tau^Y_{\rm ov}$.
\end{proof}
For the bounds this gives nothing new. By Lemma~\ref{OV:lem-order}, $\{\tau_{\rm blk}\le t\}$ lies in the union of
$F^c$ (stationary start only), $\{\tau_{\rm miss}\le t\}$ and $\{\tau^Y_{\rm ov}\le t\}$; off the null set of
Lemma~\ref{D:LT-Lem42}, the last two lie, on $F$ or from empty, in the union of a (B0) event and a (B1) or (B2) event of
$Y$ in $(0,t]$ (Lemma~\ref{D:LT-Lem42}, and $\tau^Y_{\rm ov}$ is a (B1) event). As in the proof of
Theorem~\ref{D:LT-ThmL2}(a), (b), with Lemma~\ref{D:LT-Lem44}, $P(\tau_{\rm blk}\le t)\le a_\pi+\beta t$ from the
stationary all-hit state and $P(\tau_{\rm blk}\le t)\le\beta t/\pi(\varnothing)$ from empty: the first-miss bounds
themselves.

\subsection{The product form with the residuals in the state}\label{PF:sec}

Status: \status{PFTHM}.

The lifetime results of App.~\ref{app:life} use the stationary law of an open network of one processor-sharing
station and one infinite-server station (the all-hit network $Y$ of App.~\ref{D:LT-sec4}). This section shows that
this law is stationary, with the residual works and the residual tool times in the state, for a class of networks
that contains $Y$, and then derives the statements that the paper reads off it. It adds three things.
(1) Theorem~\ref{PF:thm-A}: the stationarity of the product form, for networks whose processor-sharing nodes have
deterministic works and whose infinite-server nodes have any stay law of finite mean without an atom at $0$, open and
closed.
(2) Three readings: Corollary~\ref{PF:cor-A1}, the product form of App.~\ref{D:LT-FactPF} and \ref{PR:fact}, parts (i)
to (iii); Corollary~\ref{PF:cor-A2}, the network with a record of Lemma~\ref{SH:lem-aug} for any tool law;
Corollary~\ref{PF:cor-A3}, the closed network of Remark~\ref{CN:rem-cpf}.
(3) Lemma~\ref{PF:lem-A4}, the rates of the transitions of the open network, and Lemma~\ref{PF:lem-A5}, the absence of
simultaneous events.

The lifetime proof of App.~\ref{D:LT-sec4} (Lemmas~\ref{D:LT-Lem43} and~\ref{D:LT-Lem44}, Theorem~\ref{D:LT-ThmL2})
uses parts (i) to (iii) of the product form of App.~\ref{D:LT-FactPF}: the law of the state,
the residual works, and stationarity with the residual works in the state. Corollary~\ref{PF:cor-A1} establishes these
parts. The lifetime proof does not use part (iv), the insensitivity of the law of the state to the law of the works;
part (iv) is not proved here. The product form is the classical insensitivity of processor-sharing stations, which
\citet{zachary2007note} states with the residual workloads in the state. No theorem of that paper is used below; the
proof is for deterministic works, and uses the standard construction of a piecewise-deterministic Markov process only
for the existence of the semigroup (Lemma~\ref{PF:lem-pdmp}).

Theorem~\ref{PF:thm-A} is a statement about the model (processor sharing, Poisson arrivals, keep
mode, no cap); it says nothing about an engine. It gives no uniqueness of the stationary law and no convergence in
law. All rates are multiples of $\lref=0.071534$ sessions per second, the calibration rate of the
model ($\lmiss=\lref$, $\mustar=1$; Sec.~\ref{sec:mapping}).

\subsubsection{Networks, the product-form law, and the stationarity theorem}\label{PF:sec-net}

\begin{definition}[Networks with the residuals in the state]\label{PF:def-net}
A \emph{network} has finitely many nodes, split into processor-sharing nodes (the set $\mathcal P$) and
infinite-server nodes (the set $\mathcal I$).
\begin{itemize}[leftmargin=*, itemsep=1pt]
\item[(N1)] For $i\in\mathcal P$: a deterministic work $c_i>0$; $c_{\min}=\min_{i\in\mathcal P}c_i$. There is one
unit-rate processor-sharing station: if $J$ individuals of $\mathcal P$-nodes are present, each is served at speed
$1/J$ (its residual work decreases at speed $1/J$; nothing moves if $J=0$). An individual of node $i$ enters with
residual $c_i$.
\item[(N2)] For $i\in\mathcal I$: a stay law $F_i$ on $(0,\infty)$ with $F_i(\{0\})=0$ (no atom at $0$; atoms elsewhere
are allowed), mean $d_i<\infty$ and survival function $S_i(y)=P(\text{stay}>y)$. An individual entering $i$ draws a
stay from $F_i$, independent of everything; its residual stay decreases at speed $1$.
\item[(N3)] Routing: a substochastic matrix $Q=(q_{ij})$ with exit probabilities $q_{i0}=1-\sum_jq_{ij}$. When the
residual of an individual reaches $0$ it moves to node $j$ with probability $q_{ij}$ (a new residual work or stay is
drawn) or leaves. Every cycle $i_1\to\dots\to i_m\to i_1$ with positive routing probabilities contains a node of
$\mathcal P$ (no zero-length loops among the nodes of $\mathcal I$; this holds in Corollaries~\ref{PF:cor-A1}
to~\ref{PF:cor-A3}).
\item[(O)] \emph{Open network.} External Poisson arrivals into node $j$ at rate $\lambda_j\ge0$,
$\Lambda=\sum_j\lambda_j>0$. The spectral radius of $Q$ is $<1$, so $\varrho=\lambda(I-Q)^{-1}$ solves the traffic
equations $\varrho_j=\lambda_j+\sum_i\varrho_iq_{ij}$; all $\varrho_j>0$ (nodes that are not reached are dropped); and
$\varrho_{\rm h}:=\sum_{i\in\mathcal P}\varrho_ic_i<1$.
\item[(C)] \emph{Closed network.} $\lambda=0$, $Q$ stochastic, a fixed number $n\ge1$ of individuals, and a vector
$\varrho>0$ with $\varrho Q=\varrho$ (any positive solution; only ratios matter).
\end{itemize}
The state is the finite set of individuals, each with its node and residual. Residual coordinates live in $(0,c_i]$
for $i\in\mathcal P$ and in $(0,\infty)$ for $i\in\mathcal I$. Write $J(\xi)$ for the number of $\mathcal P$-individuals
and $N(\xi)$ for the number of individuals of a configuration $\xi$.
\end{definition}

\paragraph{The law $\pi$.} Configurations $\xi$ are unordered finite sets of individuals $w=(i(w),y_w)$. The reference
measure $\mathsf L$ (Lebesgue-Poisson) is, on the configurations with node numbers $(n_i)$, the measure
$\prod_i\mathrm{Leb}^{n_i}/n_i!$ on the coordinate boxes. The density is
\[
p(\xi)=c_\pi\,J(\xi)!\prod_{w\in\xi}\varrho_{i(w)}\prod_{w\in\xi,\ i(w)\in\mathcal I}S_{i(w)}(y_w),
\]
with $c_\pi=(1-\varrho_{\rm h})\exp\big(-\sum_{i\in\mathcal I}\varrho_id_i\big)$ in the open case and $c_\pi=c_n$, the
constant that makes $p\,\mathsf L$ a probability on $\{N=n\}$, in the closed case. Put $\pi=p\,\mathsf L$. Let $P_t$ be
the transition kernels of the Markov process of the network (state with residuals), and $\|\mu-\nu\|=\int|d\mu-d\nu|$
the total variation. Put $\varepsilon_0=c_{\min}/2$ and $\eta(\varepsilon)=\max_{i\in\mathcal I}F_i(\varepsilon)$
($\eta=0$ if $\mathcal I=\varnothing$); $\eta(\varepsilon)\to0$ as $\varepsilon\to0$ by right-continuity and
$F_i(0)=0$. Let $d_*=\min(c_{\min},\min_{i\in\mathcal I}d_i)$. The time to event of an individual is $\tau_w=Jy_w$ for a
node of $\mathcal P$ and $\tau_w=y_w$ for a node of $\mathcal I$ (its residual divided by its speed). $\bar c$ denotes a
constant that depends only on the network and may change from line to line. Two elementary inequalities are used
repeatedly.

(I1) For a survival function $S$ and $b\ge0$: $\int_0^\infty\big(S(y)-S(y+b)\big)dy=\int_0^bS\le b$.

(I2) For numbers $u_q,v_q\in[0,1]$: $\big|\prod u_q-\prod v_q\big|\le\sum|u_q-v_q|$; and if $h_q\in[0,1]$, then
$\prod(1-h_q)=1-\sum h_q+R$ with $0\le R\le\sum_{q<q'}h_qh_{q'}$.

\begin{lemma}[Moments and the Mecke formula\qstatus{PFLEM}{; }{}]\label{PF:lem-mom}
(a) $\pi$ is a probability measure with the structure stated in Theorem~\ref{PF:thm-A}, and $E_\pi N^2<\infty$.
(b) (Mecke.) For measurable $g\ge0$,
$\int\sum_{w\in\xi}g(w,\xi\setminus w)\,\mathsf L(d\xi)=\sum_{i}\int dy\int g((i,y),R)\,\mathsf L(dR)$, the sum over the
nodes $i$ and the integral over $y$ in the coordinate range of $i$.
(c) For a configuration $R$ and an individual $w$ of node $i$ at residual $y$: $p(R+w)=(J_R+1)\varrho_ip(R)$ if
$i\in\mathcal P$ (for every $y$), and $p(R+w)=\varrho_iS_i(y)p(R)$ if $i\in\mathcal I$. (In the closed case $p$
in~(c) is
the formula above with the constant $c_n$ on configurations of every size, so that no ratio $c_n/c_{n-1}$ appears;
only the case in which $R+w$ has $n$ individuals is used.)
\end{lemma}
\begin{proof}
(a) By the multinomial theorem, the sum over the node numbers with total $J=j$ of
$\frac{j!}{\prod n_i!}\prod_{i\in\mathcal P}(\varrho_ic_i)^{n_i}$ is $\varrho_{\rm h}^{\,j}$, so the $\mathcal P$
part has
mass $(1-\varrho_{\rm h})\sum_j\varrho_{\rm h}^{\,j}=1$. The density, with respect to $\prod\mathrm{Leb}^{n_i}/n_i!$, of
i.i.d.\ uniform residuals given the numbers is $\prod n_i!\,c_i^{-n_i}$ times the probability of the numbers, which
gives $(1-\varrho_{\rm h})J!\prod\varrho_i^{n_i}$. For the nodes of $\mathcal I$, Poisson($\varrho_id_i$) numbers with
i.i.d.\ residuals of density $S_i/d_i$ give $e^{-\varrho_id_i}\prod\varrho_iS_i(y_q)$ with respect to the same kind of
measure. Moments: $J$ is geometric, the numbers at the nodes of $\mathcal I$ are Poisson, with finite means
$\varrho_id_i$. In the closed case $N=n$ is bounded.
(b) is the definition of $\mathsf L$. (c) is read from the formula for $p$: the factor $J!$ goes from $J_R!$ to
$(J_R+1)!$.
\end{proof}

\begin{lemma}[The process; no accumulation of events\qstatus{PFLEM}{; }{}]\label{PF:lem-pdmp}
The network is a piecewise-deterministic Markov process in the sense of \citet[Ch.~2]{davis1993markov}:
deterministic flow between
events, the events being the Poisson arrivals (constant total rate $\Lambda$) and the instants at which a residual
hits $0$. From any finite state, almost surely there are finitely many events in bounded intervals, and the kernels
$P_t$ form a semigroup.
\end{lemma}
\begin{proof}
Arrivals in $[0,t]$ are finitely many. An individual in a node of $\mathcal P$ stays there at least $c_{\min}$ (the
speed is at most $1$), so in $[0,t]$ it makes at most $t/c_{\min}+1$ visits to nodes of $\mathcal P$; between two such
visits it passes through nodes of $\mathcal I$ along a path that, by (N3), has at most $|\mathcal I|$ nodes, each stay
being positive. Explicitly, with $n_0$ individuals at time $0$ and $A_t\sim\mathrm{Poisson}(\Lambda t)$ arrivals in
$[0,t]$: an individual makes at most $t/c_{\min}+2$ visits to nodes of $\mathcal P$ (the first may be partial), and
before the first, between, and after the last at most $|\mathcal I|$ visits to nodes of $\mathcal I$ (the nodes of
$\mathcal I$ carry no cycle by (N3), so a path through them alone has at most $|\mathcal I|$ nodes). Hence the number of
events in $[0,t]$ is at most $(n_0+A_t)(|\mathcal I|+1)(t/c_{\min}+2)$, whose expectation is finite for every start;
this
is the condition $E\,N_t<\infty$ of \citet[Sec.~24]{davis1993markov}, not only $N_t<\infty$ almost surely.
The semigroup property
is the Markov property of a piecewise-deterministic process without accumulation of jumps
\citep[Secs.~24 and~25]{davis1993markov}.
Alternatively, and this is the construction used here, one builds the process pathwise from the arrival times and the
stays, drawn at entry independently of everything, with a fixed measurable order to break ties between simultaneous
events from an arbitrary state; the residuals are in the state, so the Markov property is immediate. This avoids the
requirement of the framework of \citet{davis1993markov} that the state spaces be open sets:
the entry point $y=c_i$ of a node of
$\mathcal P$ lies on the closed edge. Ties do not occur from $\pi$ or from the empty state (Lemma~\ref{PF:lem-A5}).
\end{proof}

\begin{lemma}[The skeleton inequality\qstatus{PFLEM}{; }{}]\label{PF:lem-skel}
If $\|\pi P_\varepsilon-\pi\|=o(\varepsilon)$ as $\varepsilon\to0$, then $\pi P_t=\pi$ for all $t\ge0$.
\end{lemma}
\begin{proof}
For $n\ge1$ and $\varepsilon=t/n$: $\|\pi P_t-\pi\|\le\sum_{k<n}\|\pi P_\varepsilon P_{k\varepsilon}-\pi
P_{k\varepsilon}\|
\le n\|\pi P_\varepsilon-\pi\|=t\,o(\varepsilon)/\varepsilon\to0$, since Markov kernels are contractions in total
variation: $\|\mu P-\nu P\|\le\|\mu-\nu\|$.
\end{proof}

\begin{proposition}[Total-variation estimate for one short step\qstatus{PFLEM}{; }{}]\label{PF:prop-tv}
Under (N1) to (N3) and (O) or (C), with $\pi$ as above, $\|\pi P_\varepsilon-\pi\|\le\bar c\,\big(\varepsilon^2+
\varepsilon\,\eta(\varepsilon)\big)$ for $\varepsilon<\varepsilon_0$.
\end{proposition}
\begin{proof}
Let $X_0\sim\pi$, let $\mathcal K_\varepsilon=\#\{w:y_w\le\varepsilon\}$ (any node), let $\mathcal A_\varepsilon$ be the
number of arrivals in $(0,\varepsilon]$ and $\mathcal E_\varepsilon$ the number of events in $(0,\varepsilon]$. Since
the
speeds are at most $1$, an individual present at $0$ can have its event in $(0,\varepsilon]$ only if
$y_w\le\varepsilon$.

\emph{Step 1: two or more events are rare.} $\mathcal E_\varepsilon\ge2$ implies one of: (i) $\mathcal
K_\varepsilon\ge2$;
(ii) $\mathcal K_\varepsilon\ge1$ and $\mathcal A_\varepsilon\ge1$; (iii) $\mathcal A_\varepsilon\ge2$; (iv) the
first event
creates an individual of a node of $\mathcal I$ whose stay is $\le\varepsilon$ and a further event follows. (An
individual of a node of $\mathcal P$ created in $(0,\varepsilon]$ has time to event $\ge c_{\min}>\varepsilon$; an
individual present at $0$ with $y>\varepsilon$ has no event in $(0,\varepsilon]$.) Given the classes, under $\pi$ the
residuals are independent with $P(y\le\varepsilon)\le\varepsilon/d_*$ per individual (uniform on $\mathcal P$; density
$S/d\le1/d$ on $\mathcal I$). Hence
$P(\mathrm i)\le E[\mathcal K_\varepsilon(\mathcal K_\varepsilon-1)]\le E[N^2]\varepsilon^2/d_*^2$,
$P(\mathrm{ii})\le E[\mathcal K_\varepsilon]\Lambda\varepsilon\le E[N]\Lambda\varepsilon^2/d_*$,
$P(\mathrm{iii})\le(\Lambda\varepsilon)^2$, and
$P(\mathrm{iv})\le(E[\mathcal K_\varepsilon]+\Lambda\varepsilon)\eta(\varepsilon)\le\bar
c\,\varepsilon\eta(\varepsilon)$.
So $P(\mathcal E_\varepsilon\ge2)\le\bar c(\varepsilon^2+\varepsilon\eta(\varepsilon))$. Write
$\pi P_\varepsilon=\pi^{(0)}+\pi^{(1)}+\pi^{(\ge2)}$ with $\pi^{(r)}=E_\pi[\,\cdot\,;\mathcal E_\varepsilon=r]$ (the
law of
$X_\varepsilon$ on that event). It remains to show $\|\pi^{(0)}+\pi^{(1)}-\pi\|\le\bar
c(\varepsilon^2+\varepsilon\eta)$.

\emph{Step 2: no event.} $\{\mathcal E_\varepsilon=0\}$ is the event that there is no arrival (probability
$e^{-\Lambda\varepsilon}$, independent of the state) intersected with $\{\xi\in\mathcal S_\varepsilon\}$,
$\mathcal S_\varepsilon=\{\tau_w>\varepsilon\text{ for all }w\}$. On it $X_\varepsilon=\Phi_\varepsilon(\xi)$: the
$\mathcal P$ coordinates decrease by $\varepsilon/J$ and the $\mathcal I$ coordinates by $\varepsilon$.
$\Phi_\varepsilon$
is a translation on each $J$-sector, hence preserves $\mathsf L$, and maps $\mathcal S_\varepsilon$ onto
$\mathcal S'_\varepsilon$, the set of configurations $\zeta$ with all coordinates positive in which every
$\mathcal P$ coordinate satisfies $y\le c-\varepsilon/J(\zeta)$. Since $p$ does not depend on the $\mathcal P$
coordinates,
\begin{equation}\label{PF:eq-pi0}
\pi^{(0)}(d\zeta)=e^{-\Lambda\varepsilon}\,c_\pi J!\prod\varrho\prod_{\mathcal I}S(y+\varepsilon)\,
\mathbf 1_{\mathcal S'_\varepsilon}(\zeta)\,\mathsf L(d\zeta).
\end{equation}

\emph{Step 3: one event; the exact flux of the departures.} \emph{One departure.} By Mecke, the measure of the event
``an individual $w$ of node $i$ has $\tau_w\in ds$, the others are in $dR$'' is, for $i\in\mathcal P$ ($y_w=s/J$,
$J=J_R+1$, $dy=ds/J$), $p(R+w)\,ds/(J_R+1)=\varrho_ip(R)\,ds$ (Lemma~\ref{PF:lem-mom}(c)); for $i\in\mathcal I$
($y_w=s$) it is $\varrho_iS_i(s)p(R)\,ds$, and $S_i(s)\in[1-\eta,1]$ for $s\le\varepsilon$. So the \emph{departure flux}
of node $i$ at the configuration $R$ of the others is $\varrho_ip(R)$ (up to a factor in $[1-\eta,1]$ for the nodes of
$\mathcal I$). Summed with the arrivals, the \emph{entry flux} into node $j$ at $R$ is, by the traffic equations,
\begin{equation}\label{PF:eq-flux}
\begin{split}
&\lambda_jp(R)+\sum_iq_{ij}\varrho_ip(R)=\varrho_jp(R)\\
&\qquad\text{(up to factors in }[1-\eta,1]\text{ on departures
from }\mathcal I).
\end{split}
\end{equation}
This is the balance identity; it is the only place where the traffic equations are used. The exit flux is $\sum_iq_{i0}\varrho_ip(R)=\Lambda p(R)$ (open:
$\sum_i\varrho_iq_{i0}=\sum_j\lambda_j$ from summing the traffic equations; closed: no exits).

\emph{Step 4: freezing the others.} Between the event at time $s$ and time $\varepsilon$ the other individuals have
moved
by at most $\varepsilon$ in each coordinate (every speed is $\le1$). Let $\vartheta_{a,b}$ shift the $\mathcal P$
coordinates down by $a$ and the $\mathcal I$ coordinates down by $b$, with $a,b\in[0,\varepsilon]$. By (I1), (I2) and
Lemma~\ref{PF:lem-mom}(b), (c), the total variation $\|p\mathsf L-(p\mathsf L)\circ\vartheta_{a,b}^{-1}\|$, restricted
to the configurations with all coordinates positive after the shift, is at most
\[
\begin{split}
&\int p\Big[\mathbf 1\{\text{some }\mathcal P\text{ coordinate}>c-a\}\\
&\qquad+\sum_{w\in\mathcal I\text{-individuals}}
\frac{S(y_w)-S(y_w+b)}{S(y_w)}\Big]d\mathsf L\\
&\qquad\le\varepsilon\Big(\frac{E_\pi J}{c_{\min}}+\sum_{i\in\mathcal I}\varrho_i
\Big)=\bar c_1\varepsilon.
\end{split}
\]
The measure of the time of the departing individual is $\varrho_i\,ds$ with $s$ integrated over $(0,\varepsilon)$, so
replacing the configuration of the others at time $\varepsilon$ by the configuration at the event (frozen) costs at most
$\bar c_1\varepsilon\,(\sum_i\varrho_i+\Lambda)\varepsilon=O(\varepsilon^2)$ in total variation, for each of the
finitely
many event types. The shift depends on the sector and on $s$ (when $J$ changes at $s$ a $\mathcal P$ coordinate has
moved by $s/J_R+(\varepsilon-s)/(J_R\pm1)$); the bound is applied sector by sector and for each $s\in(0,\varepsilon)$,
and it uses only that the shifts $a$ and $b$ are in $[0,\varepsilon]$ (speeds $\le1$). The same bound covers the case of
an arrival (the others at time $s$ have the density $p$ shifted by at most $\varepsilon$).

\emph{Step 5: where the mass of one event lands (target $\zeta$ at time $\varepsilon$).} Let
$\mathrm{Str}(\zeta)=\{w\in\mathcal P:c_{i(w)}-\varepsilon/J(\zeta)<y_w\le c_{i(w)}\}$.
(a) \emph{Entrant into $\mathcal P$.} An entrant into the node $j\in\mathcal P$ at time $s$ has at time $\varepsilon$
the
coordinate $c_j-(\varepsilon-s)/J(\zeta)$ with $J(\zeta)=J_R+1$, so $ds=J(\zeta)\,dy$. By~\eqref{PF:eq-flux} and
Lemma~\ref{PF:lem-mom}(c), the density of one event at $\zeta=R+w'$ with $w'\in\mathrm{Str}$, with $R$ frozen, is
$J(\zeta)\varrho_jp(R)=(J_R+1)\varrho_jp(R)=p(\zeta)$: \emph{exactly $p$}. $\pi^{(0)}$ is zero there
by~\eqref{PF:eq-pi0}.
(Any $\zeta$ with two or more $\mathcal P$ coordinates in strips has $\pi$-mass at most $E[J^2]\varepsilon^2/c_{\min}^2$
and one-event mass $O(\varepsilon^2)$; it is neglected.)
(b) \emph{Entrant into $\mathcal I$.} An entrant into the node $j\in\mathcal I$ at time $s$ has the stay $Z'\sim F_j$
and at time $\varepsilon$ the coordinate $Z'-(\varepsilon-s)$; its density in the coordinate $y$ is
$\varrho_jp(R)\int_0^\varepsilon F_j(dy+u)\,du=\varrho_jp(R)\,[F_j(y+\varepsilon)-F_j(y)]$ for all $y>0$ (Fubini;
atoms of
$F_j$ create a density of height $1$ on an interval of length $\varepsilon$, which is no difficulty). Entrants with
$Z'\le\varepsilon-s$ are paths with two events, already in $\pi^{(\ge2)}$. With $p(\zeta)=\varrho_jS_j(y)p(R)$ this is
$p(\zeta)\,\big(S_j(y)-S_j(y+\varepsilon)\big)/S_j(y)$ (zero if $S_j(y)=0$).
(c) \emph{Exit.} Target $\zeta=R$: the density is $\Lambda\varepsilon\,p(R)$ (open case).
(d) \emph{A strip occupied by an individual that is not the entrant.} After a departure from $\mathcal P$ (to
$\mathcal I$,
to $\mathcal P$, or out) $J$ drops from $J_R+1$ to $J_R$ (or stays equal for a move within $\mathcal P$), and the other
$\mathcal P$ individuals move by $s/(J_R+1)+(\varepsilon-s)/J_R<\varepsilon/J_R$ (exit or move to $\mathcal I$; for a
move
within $\mathcal P$ the entrant is case (a)). So another individual that started near its work $c$ can land in
$\mathrm{Str}(\zeta)$, whose width is $\varepsilon/J(\zeta)=\varepsilon/J_R$; it must have started with
$y>c-\varepsilon/J_R$
(movement is downward). These targets are not covered by (a). Their one-event mass is at most the mass of the
one-event flux, $O(\varepsilon)$, times the $\pi$-probability that a $\mathcal P$ coordinate is within $\varepsilon$ of
its work, at most $E_\pi[J]\varepsilon/c_{\min}$ by Lemma~\ref{PF:lem-mom}(a) (residuals uniform given the classes);
that
is $O(\varepsilon^2)$. The same holds for the cases of an entrant into $\mathcal I$, an exit and an arrival with
another individual in the strip. In~\eqref{PF:eq-pi0} the no-event term vanishes on the strips by the definition of
$\mathcal S'_\varepsilon$, and $\pi$ itself has mass $O(\varepsilon)$ on these strips, but it is produced there by (a),
not by (d).

\emph{Step 6: the identity.} For $\zeta$ with no $\mathcal P$ coordinate in $\mathrm{Str}(\zeta)$, and with
$h_w=(S(y_w)-S(y_w+\varepsilon))/S(y_w)\in[0,1]$ for the individuals $w$ of $\mathcal I$, the density of
$\pi^{(0)}+\pi^{(1)}$ is
\[
p(\zeta)\Big[e^{-\Lambda\varepsilon}\prod_w(1-h_w)+\Lambda\varepsilon+\sum_wh_w\Big]+(\text{errors of Step 4}).
\]
By (I2) and $e^{-x}=1-x+O(x^2)$, the bracket is $1+E_1+R$, where $E_1$ collects
$e^{-\Lambda\varepsilon}-1+\Lambda\varepsilon=O(\varepsilon^2)$, the cross term
$(1-e^{-\Lambda\varepsilon})\sum_wh_w$ (it is
$(e^{-\Lambda\varepsilon}-1)$ times $-\sum_wh_w$, about $+\Lambda\varepsilon\sum_wh_w$) and the term
$(e^{-\Lambda\varepsilon}-1)R$, with $0\le R\le\sum_{w<w'}h_wh_{w'}$. The bound on $E_1$ is in mass, not pointwise:
$\int p|E_1|\,d\mathsf L\le\bar c\varepsilon^2+\Lambda\varepsilon\int p\sum_wh_w\,d\mathsf L\le\bar c\varepsilon^2+
\Lambda\varepsilon\,(\sum_{i\in\mathcal I}\varrho_i)\varepsilon=O(\varepsilon^2)$ by Mecke and (I1); by Mecke and (I1),
$\int pR\,d\mathsf L\le(\sum_{i\in\mathcal I}\varrho_i)^2\varepsilon^2$; and the term $(e^{-\Lambda\varepsilon}-1)R$
has mass
at most $\Lambda\varepsilon(\sum_{i\in\mathcal I}\varrho_i)^2\varepsilon^2=O(\varepsilon^3)$, inside the
$O(\varepsilon^2)$
above. For $\zeta$ with exactly one $\mathcal P$ coordinate in $\mathrm{Str}$: Step 5(a) gives $p(\zeta)$ plus the same
terms for $\mathcal I$ (the loss $\prod(1-h)$ is absent there, but the product of the two small quantities is
$O(\varepsilon^2)$ in mass). Everything else (two or more $\mathcal P$ coordinates in strips, the case 5(d), and the
strip target when an other individual of a node of $\mathcal I$ also changed) has mass $O(\varepsilon^2)$. The one-event
term of an entrant into $\mathcal I$ carries the survival factor $\prod_{w'\ne w}(1-h_{w'})$ of the other individuals of
$\mathcal I$ (they must not end in $(0,\varepsilon]$, else there are two events); dropping it costs
$\int p\sum_{w\ne w'}h_wh_{w'}\,d\mathsf L=O(\varepsilon^2)$ by Mecke and (I1), the same remainder $R$. The factors
$[1-\eta,1]$ on the departures from $\mathcal I$ in~\eqref{PF:eq-flux} contribute $O(\eta)\cdot O(\varepsilon)$. Hence
$\|\pi^{(0)}+\pi^{(1)}-\pi\|\le\bar c(\varepsilon^2+\varepsilon\eta(\varepsilon))$. In the closed case there are no
arrivals or exits, $\Lambda=0$, $N=n$ is bounded, and~\eqref{PF:eq-flux} reads $\sum_iq_{ij}\varrho_i=\varrho_j$. The
normalisations of (a) and (b) of Theorem~\ref{PF:thm-A} are Lemma~\ref{PF:lem-mom}.
\end{proof}

\begin{theorem}[Product form with the residuals in the state\qstatus{PFTHM}{; }{}]\label{PF:thm-A}
(a) \emph{Open network} under (N1) to (N3) and (O). $\pi$ is a probability measure: $J$ is geometric,
$P(J=j)=(1-\varrho_{\rm h})\varrho_{\rm h}^{\,j}$; given $J$, the $\mathcal P$-individuals are i.i.d., with node $i$
with probability $\varrho_ic_i/\varrho_{\rm h}$ and residual uniform on $(0,c_i)$; independently, for each node
$i\in\mathcal I$ the individuals form a Poisson process on $(0,\infty)$ with intensity $\varrho_iS_i(y)\,dy$ (a Poisson
number of mean $\varrho_id_i$, with i.i.d.\ residuals of the equilibrium density $S_i/d_i$). The Markov process of the
network (state with residuals) satisfies $\pi P_t=\pi$ for every $t\ge0$.

(b) \emph{Closed network} under (N1) to (N3) and (C). $\pi_n$ is stationary. Its node numbers have
$P(n_i)\propto J!\prod_{i\in\mathcal P}(\varrho_ic_i)^{n_i}/n_i!\prod_{i\in\mathcal I}(\varrho_id_i)^{n_i}/n_i!$ and,
given
them, the residuals are independent: uniform on $(0,c_i)$ at the nodes of $\mathcal P$, of the equilibrium density
$S_i/d_i$ at the nodes of $\mathcal I$. Stationarity of this one law is all that is asserted: uniqueness of the
stationary law, and convergence to it from other starts, are not asserted, in (a) or in (b).
\end{theorem}
\begin{proof}
By Lemma~\ref{PF:lem-pdmp} the kernels $P_t$ form a semigroup. By Proposition~\ref{PF:prop-tv},
$\|\pi P_\varepsilon-\pi\|\le\bar c(\varepsilon^2+\varepsilon\eta(\varepsilon))=o(\varepsilon)$. By
Lemma~\ref{PF:lem-skel}, $\pi P_t=\pi$ for every $t\ge0$. The structure of $\pi$ and its normalisation are
Lemma~\ref{PF:lem-mom}(a).
\end{proof}

\paragraph{Where the hypotheses enter.} $\varrho_{\rm h}<1$: a probability exists. $F_i(0)=0$: $S_i(0+)=1$, the
flux~\eqref{PF:eq-flux} and $\eta\to0$. Finite means: the Poisson and normalising sums, and the density $S/d$. Works of
$\mathcal P$ positive and deterministic: the strips of Step 5(a) and $\varepsilon_0$. (N3): no accumulation of events.
The traffic equations: the flux~\eqref{PF:eq-flux}.

\paragraph{Why only stationarity.} For the closed cycle with one node of $\mathcal P$ of work $1$ and one node of
$\mathcal I$ with the constant stay $2$ and $n=3$, started with the three individuals at the node of $\mathcal P$ with
residual $1$, the individuals leave the node of $\mathcal P$ together at time $3$, return together at time $5$, and so
on. The time average of this periodic orbit over one period is a second invariant law, under which $J$ is $0$ for $2$
of every $5$ time units, $P(J=0)=2/5$. Under $\pi_3$ the node numbers have traffic intensities $1$, work $c=1$ and
stay $d=2$: $P(J=j)\propto2^{3-j}/(3-j)!$, that is $4/3,\ 2,\ 2,\ 1$ for $j=0,\dots,3$, so
$P(J=0)=4/19$.

\subsubsection{Readings of Theorem~\ref{PF:thm-A}: the all-hit network, the network with a record, the closed network}
\label{PF:sec-cor}

\begin{corollary}[The product form of App.~\ref{D:LT-FactPF}, parts (i) to (iii)\qstatus{PFCOR}{; }{}]\label{PF:cor-A1}
Let $Y$ be the all-hit network of App.~\ref{D:LT-sec4}: nodes $P_k$ of $\mathcal P$ with works $c_1=c^m_1$ and
$c_k=c^h_k$ ($k\ge2$); nodes $T_k$ of $\mathcal I$ ($1\le k\le K-1$) with the stay law $\mathrm{Exp}(\bar z)$;
external Poisson($\lambda$) arrivals into $P_1$; routing $P_k\to T_k$ with probability $G_{k+1}/G_k$, exit
otherwise ($G_{K+1}=0$), and $T_k\to P_{k+1}$ (nodes that are not reached are dropped); and $\rhoh=\lambda W_h<1$,
$W_h=\sum_kG_kc_k$. Then $\varrho_{P_k}=\lambda G_k$, $\varrho_{T_k}=\lambda G_{k+1}$, the nodes satisfy (N1) to (N3)
and (O), and by Theorem~\ref{PF:thm-A}(a) the law $\pi$ has the form of App.~\ref{D:LT-FactPF}: (a) the number $J$ at
the server is geometric, $\pi(J=j)=(1-\rhoh)\rhoh^{\,j}$, and given $J=j$ the $j$ customers carry i.i.d.\ (class,
residual) pairs, class $k$ with probability $p_k=\lambda G_kc_k/\rhoh$ and residual $\mathrm{Uniform}(0,c_k)$ given
class $k$; (b) independently, the tool-class counts $I_k$ are independent Poisson($\nu_k$) with
$\nu_k=\lambda G_{k+1}\bar z$, and the residual tool times are i.i.d.\ $\mathrm{Exp}(\bar z)$, independent of the
server part. The three readings of App.~\ref{D:LT-FactPF} hold: (i) the stationary law of the state is the product of
the law of the processor-sharing station in (a) and the independent Poisson tool-class counts in (b); (ii) in that
law, given $J=j$, the $j$ customers carry i.i.d.\ (class, residual) pairs with class probabilities $p_k$ and residual
$\mathrm{Uniform}(0,c_k)$, independent of the tool-class counts; (iii) the Markov process whose state contains the
residual works and the residual tool times is stationary when started from $\pi$, and so is the process $Y^{\mathbb M}$
obtained by dropping the residual tool times (a function of a stationary process). Part (iv) of
App.~\ref{D:LT-FactPF}, the insensitivity of the law of the state to the law of the works, is not covered and is not
used in the paper. The same statement holds with $\mathrm{Exp}(\bar z)$ replaced by any $F$ with $F(\{0\})=0$ and
finite mean $\bar z$, the residual tool times being i.i.d.\ with the density $P(Z>r)/\bar z$.
\end{corollary}
\begin{proof}
$\varrho_{P_k}=\lambda G_k$ and $\varrho_{T_k}=\lambda G_{k+1}$ solve the traffic equations (open case), and
$\varrho_{\rm h}=\sum_k\lambda G_kc_k=\lambda W_h=\rhoh$. Then $p_k=\varrho_{P_k}c_k/\varrho_{\rm h}$ and
$\nu_k=\varrho_{T_k}\bar z$; the equilibrium density $S/d$ of $\mathrm{Exp}(\bar z)$ is $\mathrm{Exp}(\bar z)$, and for
a general $F$ it is $P(Z>r)/\bar z$. Every cycle passes through a node of $\mathcal P$ (an arc out of $T_k$ goes to
$P_{k+1}$). Part (iii) is Theorem~\ref{PF:thm-A}(a); parts (i) and (ii) are its structure statement. Part (iv) is not
claimed.
\end{proof}

\begin{corollary}[The network with a record, for any tool law\qstatus{PFCOR}{; }{}]\label{PF:cor-A2}
Let $Z\sim F$ with $F(\{0\})=0$ and finite mean $\bar z$, and let $A(F)$ be the set of atoms of $F$. Let $(\delta,m)$ be
a grid, $U=m\delta$, with $j\delta\notin A(F)$ for $j=1,\dots,m$ (an \emph{admissible grid}). Let $\mathcal
N=\mathcal N_{\delta,m}$ be the network of App.~\ref{SH:sec} (the paragraph on the network with a record), in which the
tool length of a session that continues is drawn from $F$ in place of $\mathrm{Exp}(\bar z)$. Then (i) to (iv) of
Lemma~\ref{SH:lem-aug} hold with $\mathrm{Exp}(\bar z)$ replaced by $F$, in the following form. (i) $\mathcal N$ is a
network of the class (N1) to (N3), (O) (it is not claimed to be a network in the sense of any other theorem).
(ii) The law $\hat\pi$ is stationary, with the residuals in the state: the server part is as in
Corollary~\ref{PF:cor-A1}(a); independently, the numbers of sessions in the classes $(k,b,s)$ and $R_{k,g}$ are
independent Poisson variables with means $\lambda G_{k+1}P(Z\in B_b)\,d_{b,s}$ and $\lambda(G_k-G_{k+1})\delta$, where
$d_{b,s}$ is the mean stay in the stage ($\delta$ for $s<b$, $E[Z-(b-1)\delta\mid Z\in B_b]$ for $s=b$) and
$G_{K+1}=0$; and the residual stays are independent, each with the stationary residual law of its stage.
(iii) Equivalently, under $\hat\pi$ the sessions in tool calls are $I\sim\mathrm{Poisson}(\nu)$ in number with i.i.d.\
tool classes ($k$ with probability $\nu_k/\nu$), and each is in the state of a tool call of age $a$ and residual tool
time $\zeta$, the pairs $(a,\zeta)$ being i.i.d.\ with the joint law $\mu(da,dz)=\bar z^{-1}da\,F(a+dz)$ (equivalently:
the total length has the size-biased law $z\,F(dz)/\bar z$ and the age is uniform in it). The bin, age-stage and
residual-stay statements hold with $P(\text{age stage }s,\text{ bin }b,\text{ residual in }dr)=(dr/\bar z)\,P(Z\in
B_b)$ for $s<b$ and $(dr/\bar z)\,P(Z\in B_b,\ Z-(b-1)\delta\ge r)$ for $s=b$ (for $b=m+1$ read $P(Z\ge U)$). The
recorded sessions are the points of a Poisson process of rate $\lambda$ on the age interval $(0,U)$, with i.i.d.\ final
turns of the law of $T$, read on the grid; and the server part, the tool part and the record are independent.
(iv) The sessions of $\mathcal N$, started from $\hat\pi$, are $Y^{\mathbb M}$ started from $\pi$. Admissible grids
with $\delta\to0$ and $U\to\infty$ exist.
\end{corollary}
\begin{proof}
The nodes are $P_k$; $(k,b,s)$ with $1\le s\le b\le m+1$, with the stay $\delta$ for $s<b$ and the stay law $F_{(k,b)}$,
the law of $Z-(b-1)\delta$ given $Z\in B_b$, for $s=b$; and $R_{k,g}$ (stay $\delta$).
$F_{(k,b)}(\{0\})=P(Z=(b-1)\delta)/
P(Z\in B_b)$ is $0$ if and only if $(b-1)\delta$ is not an atom, for $b=1,\dots,m+1$: this is the admissibility. The
means are finite. Routing is as in Lemma~\ref{SH:lem-aug}; the arcs from one node of $\mathcal I$ to another are stage
chains (acyclic), so every cycle passes through some $P_k$. Traffic: $\varrho_{(k,b,s)}=\lambda G_{k+1}P(Z\in B_b)$ and
$\varrho_{R_{k,g}}=\lambda(G_k-G_{k+1})$. Bins with $P(Z\in B_b)=0$ are dropped, so that all $\varrho_j>0$. This gives
(i), and Theorem~\ref{PF:thm-A}(a) gives (ii). For (iii), take a tool call of class $k$ with the i.i.d.\ pair
$(a,\zeta)$ of law $\mu$. For $s<b$, $P(a\in s\delta-dr,\ a+\zeta\in B_b)=(dr/\bar z)\,P(Z\in B_b)$, by Fubini with
$\mu(da,dz)=\bar z^{-1}da\,F(a+dz)$ (for $b=m+1$ read $P(Z\ge U)$), and it is uniform in $r$: the mass is $P(Z\in
B_b)\,\delta/\bar z$, which times $\nu_k=\lambda G_{k+1}\bar z$ is the class mean of (ii) with $d=\delta$. For
$s=b$, $P(\zeta\in dr,\ a\ge(b-1)\delta,\ a+\zeta<b\delta)=(dr/\bar z)\,P(Z\in B_b,\ Z-(b-1)\delta\ge r)$, whose
integral is
$P(Z\in B_b)\,d_{bb}/\bar z$ and whose normalised form is the equilibrium density of the last-stage law,
$P(Z-(b-1)\delta>r\mid B_b)/d_{bb}$ (equal almost everywhere). Colouring (Poisson thinning) gives the independent
Poisson numbers. (iv) is as in Lemma~\ref{SH:lem-aug}: the book-keeping does not act on the sessions.
\emph{Existence of admissible grids.} The set $B=\{a/j:a\in A(F),\ j\in\mathbb N\}$ is countable. Choose $\delta_n\to0$
with $\delta_n\notin B$ and $m_n=\lceil n/\delta_n\rceil$; then $j\delta_n\notin A(F)$ for all $j$ and
$U_n=m_n\delta_n\ge n$.
\end{proof}

\begin{corollary}[The closed network of Remark~\ref{CN:rem-cpf}; stationarity only\qstatus{PFCOR}{;
}{}]\label{PF:cor-A3}
Consider the closed network of $n$ customers with the nodes $P_1,\dots,P_K$ of $\mathcal P$ (works $c_1=c^m_1$,
$c_k=c^h_k$), the nodes $T_k$ of $\mathcal I$ with any stay law of mean $\bar z$ and no atom at $0$, and the routing
$P_k\to T_k$ with probability $G_{k+1}/G_k$, $P_k\to P_1$ otherwise, $T_k\to P_{k+1}$; take
$\varrho_{P_k}=G_k$ and $\varrho_{T_k}=G_{k+1}$. With $W_h=\sum_kG_kc_k$ and $D=\bar zE[T-1]$,
\[
\pi_n(J=j)=\frac{W_h^{\,j}D^{\,n-j}/(n-j)!}{\sum_{i=0}^nW_h^{\,i}D^{\,n-i}/(n-i)!},\qquad 0\le j\le n,
\]
and $\pi_n$ is stationary (and nothing more is asserted; in particular $X(n)$ below is the throughput of the closed
network started from $\pi_n$, not a limit from every start). With $p_0(n)=\pi_n(J=0)=\big(\sum_{j=0}^n\frac{n!}{(n-j)!}
(W_h/D)^j\big)^{-1}$ the throughput of sessions (the rate at which sessions end and are replaced) is
$X(n)=(1-p_0(n))/W_h$. It depends on the tool law only through its mean.
\end{corollary}
\begin{proof}
Every cycle passes through a node of $\mathcal P$ (the only arc out of $T_k$ leads to $P_{k+1}$). Node numbers: the
multinomial
theorem on the classes of $\mathcal P$ gives $\sum J!/\prod n_k!\,\prod(G_kc_k)^{n_k}=(\sum_kG_kc_k)^J=W_h^{\,J}$, and
on the classes of $\mathcal I$ it gives $(\bar z\sum_kG_{k+1})^{n-J}/(n-J)!=D^{\,n-J}/(n-J)!$, with
$\sum_kG_{k+1}=E[T-1]$.
Only the mean of the tool law enters. Stationarity is Theorem~\ref{PF:thm-A}(b). The formula for $p_0(n)$ follows by
dividing numerator and denominator by $D^n/n!$.
\emph{The throughput identity.} Start from $\pi_n$. All expected numbers of events in a unit interval are finite
(Lemma~\ref{PF:lem-pdmp}), and in the stationary process the expected number at each node is constant (it is at most
$n$). So at each node the expected number of entries per unit time equals the expected number of exits per unit time.
Let $e_k$ be the expected number of entries into $P_k$ per unit time. An exit from $P_k$ goes to $T_k$ with probability
$G_{k+1}/G_k$, a coin independent of the past, and an exit from $T_k$ enters $P_{k+1}$; so $e_{k+1}=(G_{k+1}/G_k)e_k$
and
$e_k=G_ke_1$. A session begins at each entry into $P_1$, so $X(n)=e_1$. The expected residual work at the nodes of
$\mathcal P$ is constant in time and at most $n\max_kc_k$. Work enters at the entries, at the rate $\sum_kc_ke_k=
e_1W_h$ per unit time in expectation, and leaves at rate $1$ whenever $J\ge1$ (the total speed of the station is
$J\cdot1/J$), that is at the expected rate $1-p_0(n)$. Hence $e_1W_h=1-p_0(n)$, which is the claim.
\end{proof}

\paragraph{Values.} For the calibrated model of App.~\ref{appC1:proxy} the throughput $X(n)$ of this closed network,
in units of $\lref$, is $\num{CNX150}$ for $n=3$, $\num{CNX300}$ for $n=7$, $\num{CNX12}$ for $n=12$, $\num{CNX600}$ for
$n=14$ and $\num{CNX956}$ for $n=23$. These are values of the closed network of Corollary~\ref{PF:cor-A3}, a statement
about that network and not about the gated model $\Sigma_n$ of setting (CN) (Sec.~\ref{CN:sec}): setting (CN) assumes
exponential tool times, and its proofs use memoryless residuals at stopping times; that setting is not changed here.
For exponential tool times (the case of Remark~\ref{CN:rem-cpf}) the argument of that remark uses only the stationarity
of Theorem~\ref{PF:thm-A}(b) and is covered by this corollary.

\subsubsection{Rates of the open network, and no simultaneous events}\label{PF:sec-rates}

\begin{lemma}[Rates of the transitions\qstatus{PFA4}{; }{}]\label{PF:lem-A4}
Let the open network of Theorem~\ref{PF:thm-A}(a) start from $\pi$. For every node $c$, every bounded measurable
$\psi\ge0$ of the vector of node counts of the other individuals (the individual that moves is not counted), and every
$t\ge0$,
\[
\begin{split}
&E\Big[\sum_{\text{completions of a stay or work of node }c\text{ in }(0,t]}\psi(\text{others})\Big]\\
&\qquad=t\,\varrho_c\,
E_\pi\psi,
\end{split}
\]
and for the arrivals into node $j$ the expected sum over the arrivals in $(0,t]$ is $t\lambda_jE_\pi\psi$.
\end{lemma}
\begin{proof}
Let $\Xi(t)$ be the left side. Under stationarity (Theorem~\ref{PF:thm-A}(a), open network) $\Xi$ is additive over
windows, so $\Xi(n\varepsilon)=n\,\Xi(\varepsilon)$, and it suffices to show
$\Xi(\varepsilon)=\varepsilon\varrho_cE_\pi\psi+o(\varepsilon)$. Let $\mathcal K_\varepsilon$, $\mathcal A_\varepsilon$,
$\mathcal E_\varepsilon$ be as in Step 1 of Proposition~\ref{PF:prop-tv}.
\emph{Main term.} Let $\mathcal G$ be the event that $(\mathcal K_\varepsilon,\mathcal A_\varepsilon)\in\{(0,0),(1,0),
(0,1)\}$ and that no stay created in $(0,\varepsilon]$ is $\le\varepsilon$. On $\mathcal G$ at most one event occurs,
the
node counts of the others are those at time $0$, and the weighted number of completions of class $c$ equals
$\sum_{w\text{ of class }c}\mathbf 1\{\tau_w\le\varepsilon\}\psi(R_w)$, with $R_w$ the others; call this sum the main
term. By Mecke and Lemma~\ref{PF:lem-mom}(c), its expectation is $\varrho_cE_\pi[\psi]\int_0^\varepsilon S_c(s)\,ds$
for a
node of $\mathcal I$, which is $\varrho_c\varepsilon E_\pi\psi\,(1-o(1))$ because $S_c(0+)=1$, and exactly
$\varepsilon\varrho_cE_\pi\psi$ for a node of $\mathcal P$ (the factor $J_R+1$ cancels).
\emph{Remainder.} The difference between the true weighted count and the main term is non-zero only off $\mathcal G$.
Both are non-negative, so $|\text{true}-\text{main}|\le\max(\text{true},\text{main})$. The number of completions of any
class in $(0,\varepsilon]$ is at most the number $\mathcal E_\varepsilon$ of events, and $\mathcal E_\varepsilon\le
(\mathcal K_\varepsilon+\mathcal A_\varepsilon)(|\mathcal I|+1)$: no work of a node of $\mathcal P$ completes within
$\varepsilon$ after its creation ($c_{\min}>\varepsilon$), and an individual present at $0$ with $y>\varepsilon$ has no
event, so every event belongs to the chain of one of the $\mathcal K_\varepsilon$ initial individuals with
$y\le\varepsilon$ or of one of the $\mathcal A_\varepsilon$ arrivals, and such a chain has at most one completion or
arrival followed by at most $|\mathcal I|$ short stays, since by (N3) a chain of stays has at most $|\mathcal I|$ links.
The main term is at most $\|\psi\|\mathcal K_\varepsilon$. Hence $|\text{true}-\text{main}|\le\|\psi\|(|\mathcal I|+1)
(\mathcal K_\varepsilon+\mathcal A_\varepsilon)$, and the remainder is at most
$\|\psi\|(|\mathcal I|+1)E[(\mathcal K_\varepsilon+\mathcal A_\varepsilon)\mathbf 1_{\mathcal G^c}]$. Off $\mathcal
G$ one
of the cases (i) to (iv) of Step 1 holds, and $\mathcal A_\varepsilon$ is independent of the state:
(i) $E[\mathcal K_\varepsilon\mathbf 1\{\mathcal K_\varepsilon\ge2\}]\le E[\mathcal K_\varepsilon(\mathcal
K_\varepsilon-1)]
\le\bar c\varepsilon^2$ (as $k\le k(k-1)$ for $k\ge2$) and $E[\mathcal A_\varepsilon]P(\mathcal K_\varepsilon\ge2)\le
\bar c\varepsilon^3$;
(ii) $E[\mathcal K_\varepsilon]P(\mathcal A_\varepsilon\ge1)+E[\mathcal A_\varepsilon]P(\mathcal K_\varepsilon\ge1)\le
2\Lambda\varepsilon E[\mathcal K_\varepsilon]\le\bar c\varepsilon^2$;
(iii) $E[\mathcal A_\varepsilon\mathbf 1\{\mathcal A_\varepsilon\ge2\}]\le\Lambda^2\varepsilon^2$ and
$E[\mathcal K_\varepsilon]P(\mathcal A_\varepsilon\ge2)\le\bar c\varepsilon^3$;
(iv) given $\mathcal K_\varepsilon,\mathcal A_\varepsilon$, at most $(\mathcal K_\varepsilon+\mathcal
A_\varepsilon)|\mathcal I|$
stays are created in the chains, each $\le\varepsilon$ with probability at most $\eta(\varepsilon)$, independently, so
$E[(\mathcal K_\varepsilon+\mathcal A_\varepsilon)\mathbf 1_{(\mathrm{iv})}]\le|\mathcal I|\,\eta\,E[(\mathcal
K_\varepsilon+
\mathcal A_\varepsilon)^2]$, and $E[(\mathcal K_\varepsilon+\mathcal A_\varepsilon)^2]=E[\mathcal K_\varepsilon^2]+
E[\mathcal A_\varepsilon^2]+2E[\mathcal K_\varepsilon]E[\mathcal A_\varepsilon]\le\bar c\varepsilon$, since
$E[\mathcal K_\varepsilon^2]=E[\mathcal K_\varepsilon(\mathcal K_\varepsilon-1)]+E[\mathcal K_\varepsilon]\le\bar c
\varepsilon$.
So the remainder is $O(\varepsilon^2+\varepsilon\eta(\varepsilon))=o(\varepsilon)$.\emph{Arrivals.}
$E[\sum\psi]=\lambda_j\varepsilon E_\pi\psi+O(\varepsilon^2)$, the first arrival after $0$ being
independent of the state.
\end{proof}

\begin{lemma}[No simultaneous events\qstatus{PFTHM}{; }{}]\label{PF:lem-A5}
Under Theorem~\ref{PF:thm-A}(a), started from $\pi$ or from the empty state, almost surely no two events (arrivals,
completions at nodes of $\mathcal P$, ends of stays) occur at the same time, no event occurs at time $0$, and there are
finitely many events in bounded intervals.
\end{lemma}
\begin{proof}
Finiteness of the events: Lemma~\ref{PF:lem-pdmp}. Time $0$: $P(y_w=0)=0$, since the residual laws have densities
(uniform; $S/d$). Arrival against another event: let $a_{m-1}$ be the previous arrival epoch ($a_0=0$). The times of the
other events after $a_{m-1}$ and before the next arrival are determined by the state just after $a_{m-1}$ and by the
stays
drawn at the entries in $(a_{m-1},a_m)$. Build the evolution without the arrival by attaching to each creation a stay
variable and a routing variable (the choice among the successor states) drawn from an i.i.d.\ sequence independent of
the arrival process. The set of event times of this free evolution is a countable random set $\mathcal T_m$, a
function of
the state at $a_{m-1}$ and of that sequence, hence independent of the gap $a_m-a_{m-1}\sim\mathrm{Exp}(\Lambda)$. Given
$\mathcal T_m$ and $a_{m-1}$, the gap has a density, so $P(a_m\in\mathcal T_m)=0$; on the complement the real
evolution up
to $a_m$ coincides with the free evolution. Two events that are not arrivals at the same time $u>0$: let $u'$ be the
last
event time before $u$ ($u'=0$ if none) and choose a rational $s\in(u',u)$. At time $s$ the two individuals (both present
at $s$, since individuals created at events before $u$ exist from their creation on, and none is created in $(u',u)$)
have equal times to event, $u-s$. By Theorem~\ref{PF:thm-A} the state at time $s$ has the law $\pi$, and under $\pi$ two
individuals have equal times to event with probability $0$ (the residuals are independent with densities; $Jy_w=y_{w'}$
has probability $0$ given the rest). A countable union over the rational $s$ is null. From the empty state: $\pi$
conditioned on the empty state (which has probability $\pi(\varnothing)>0$) is the empty start, by the Markov property,
and the probability of the exceptional event given the empty state is at most its $\pi$-probability divided by
$\pi(\varnothing)$, which is $0$.
\end{proof}
The lemma is stated from $\pi$ and from the empty state only, not from an arbitrary initial state: from a fixed state
with
equal residuals (commensurate atoms, for example constant tool times) ties have positive probability. The proof differs
from the one the paper gives for exponential tool times, which uses that the residuals of tool calls are continuous
given
the past; for a law with atoms (constant tool times) the residuals of calls that start at event times are not continuous
given the past, and the stationary argument above does not need that.

%% file: sections/lean/appTime.tex
\providecommand{\supp}[1]{S.??}
\providecommand{\psref}[1]{\ifcsname r@#1\endcsname\ref{#1}\else\ref{#1}\fi}

\section{Time scales in the model}\label{app:time}

Theorem~\ref{thm:threshold}\,(ii) says that absorption comes, not when. This appendix proves what is known about time
in \modelK: (a)~without a burst, lower bounds on the time to absorption from the stationary hit state, through the
first miss (Theorem~\ref{TM:abs-low}); (b)~in the calibrated model, after a typical burst, an upper
bound on the time to absorption with probability at least an explicit bound, for blind servers of total rate at most
one ((T9$^+$), Theorem~\ref{BU:thm}); after the tests' burst, for the two classes of servers of
Theorem~\ref{BU:W-thm} (App.~\ref{BU:W-sec}), and none of useful size for any other server
(App.~\ref{TM:sec-not}). Every statement is about the model; none is an engine time.

\subsection{Setting, hypotheses and the results used}\label{TM:sec-set}

Notation is that of App.~\ref{app:model}, App.~\ref{app:capproofs} and App.~\ref{PR:sec-set}. $G_k=P(T\ge k)$; $c^m_k$,
$c^h_k$ are the works of turn $k$ on a miss and on a hit; $W_m=\sum_kG_kc^m_k=1/\lmiss$,
$W_h=E[c^m_1+\sum_{2\le k\le T}c^h_k]$, $\Delta_k=c^m_k-c^h_k$; $\Wmax=\sum_{k\le K}c^m_k$; $c_{\min}=\min_kc^h_k$. We
write $r=\lambda/\lmiss$, $r_h=W_m/W_h$ (the all-hit capacity in units of \lmiss, \num{CNWHINV} in the calibrated
model) and $\rhoh=\lambda W_h=r/r_h$, the $\rhoh$ of App.~\ref{PR:sec-set}.

\emph{The time to absorption.} $T_{\rm trap}=\sup\{S_\varphi:\varphi$ a follow-up admitted with a hit$\}$
($\sup\emptyset=0$), with $S_\varphi$ the send time of $\varphi$ (time $0$ for a follow-up waiting or running in the
initial state): the path is trapped from $T_{\rm trap}$ on; $\{T_{\rm trap}\le t_0\}$ is the event
$\mathcal T_{t_0}$ of App.~\ref{A:sec-model}, and $T_{\rm trap}$ is the smallest $t^*$ of
Theorem~\ref{thm:threshold}(ii). It is not a stopping time. $\tau_{\rm miss}$ is the admission time of
the first follow-up that misses; $\tau_1=\min(\tau_{\rm ev},\tau_{\rm miss},\tau_{\rm blk})$ is the first eviction of
the item of a present session, miss or blocked send (App.~\ref{SH:sec}).

\paragraph{Hypotheses.} Each statement lists the ones it uses.
\begin{enumerate}[label=(T\arabic*),leftmargin=*,itemsep=1pt]
\item \ModelK{} (Definition~\ref{A:modelK}), keep mode, a finite initial state, Poisson($\lambda$) fresh arrivals and
finitely many burst sessions at deterministic times, (P5) (item~\ref{A:modelK-ind}).
\item (K): every tool time, initial residuals included, is i.i.d.\ $\mathrm{Exp}(\bar z)$.
\item Sizes by turn index, $e_{j,k}=e_k$, $x_{j,k}=x_k$, with $x_1\le x_2\le\dots\le x_K$ and $x_k\le e_k$ (true in the
calibrated model, App.~\ref{CN:numbers}).
\item The server obeys (C) and (R) (App.~\ref{A:sec-model}).
\item $G_{k+1}/G_k=q$ for $1\le k<K$ (turn counts $\min(\mathrm{Geometric}(1-q),K)$, as in the calibrated model).
\item The setting (S1) to (S4) of App.~\ref{PR:sec-set}: no bursts, (T2), sizes and works by turn index with
$e_{k+1}-e_k\le g$, unit-rate processor sharing with greedy FCFS admission, $\rhoh<1$.
\item The total rate is at most one unit of work per second on every path ((Hi) with $\muhi=1$).
\item The turn counts of the burst sessions are i.i.d.\ of the law of $T$ and independent of the other families of
(P5) and of the server's randomness $U$ (Definition~\ref{A:modelK} lets them be given; this hypothesis restricts that).
\item \emph{Turn-count blindness.} For every $n$, the candidate event and the rates fixed after the $n$-th event, as
functions of $(\mathcal E_n,U)$ (item~\ref{A:modelK-con}), do not change when, for a burst session $j$ that has
arrived, the turn count $T_j$ revealed at its arrival is replaced by any $T'_j$ with $\min(T'_j,c_j+1)=\min(T_j,c_j+1)$
and its size vector by the same vector (T3); here $c_j$ is the number of turns of $j$ completed
among the first $n$ events. (The server learns whether $j$ continues only at each completion.) Unit-rate processor
sharing with greedy FCFS admission satisfies it: its rates depend only on the set of running requests, its admissions
on the reservations $e_k$ of the waiting and running requests, which by (T3) depend on the turn index only.
\end{enumerate}
\emph{Realization.} By (P5) we realize the tool times of each session as a family $(Z_{j,k})_{k\ge1}$ independent of
$T_j$, of which only $Z_{j,k}$, $k<T_j$, are used; the law of the process is unchanged. Events are ordered as in the
construction (item~\ref{A:modelK-con}), ties by the fixed strict order. A session is \emph{present at $u$} if it has
arrived at a time $\le u$ and has not ended at a time $\le u$; ``just after $L$'' means after all events at time $L$.

\paragraph{Results used, and where they are proved.}
(Q1)~The hit rule, Lemma~\ref{A:ST-A1}\,(b) (proof printed): in keep mode, for a follow-up $Q=(i,k+1)$ whose previous
completion $L$ is an event, if $Q$ hits then $D^-+s_i\le\poolM$, where $D^-=\sum_{j\in J}x_{q^*_j}$, $J$ is the set of
sessions $j\ne i$ with a request $q\prec Q$ not completed before $L$, and $q^*_j$ is $j$'s latest request sent before
the send $S$ of $Q$.
(Q2)~Memoryless residuals at stopping times, Lemma~\ref{D:T1-LemR} (proof printed in App.~\ref{app:capproofs}, through
Lemma~\ref{A:LF-Lem6}): under (T1), (T2), (T4), at an $(\mathcal F_t)$-stopping time
$\tau$, for an $\mathcal F_\tau$-measurable finite list of distinct tool calls $c$ with $\Gamma_c>\tau$, the residuals
$\Gamma_c-\tau$ are, given $\mathcal F_\tau$, i.i.d.\ $\mathrm{Exp}(\bar z)$ and independent of the arrivals after
$\tau$; a tool call that starts at $\tau$ is in the list with its full length.
(Q3)~Corollary~\ref{SH:cor}\,(a), in the setting of Theorem~\ref{SH:thm-keep} (whose proof uses the product form):
under (T6), keep mode, $Y$ from $\pi$ and $X$ from the stationary all-hit state of that theorem, for every $t\ge0$,
with probability at least $1-p_{\mathsf W}-r_{\mathsf W}t$, up to time $t$ every follow-up admitted by $X$ hits, no send
is blocked, no request waits, and $X$ has the events of $Y$.
(Q4)~The stationary law $\pi$ of the all-hit network $Y$ (App.~\ref{PR:fact}): the tool-class counts are independent
Poisson$(\nu_k)$, $\nu=\sum_k\nu_k=\lambda\bar z\sum_{k<K}G_{k+1}$, with i.i.d.\ $\mathrm{Exp}(\bar z)$ residuals
independent of the counts.
The product form behind (Q3) and (Q4) is proved in App.~\ref{PF:sec} (its classical form:
\citet{zachary2007note}).

\IfFileExists{sections/lean/appTimeSH.tex}{\input{sections/lean/appTimeSH}}{}

\subsection{Without a burst: lower bounds on the time to absorption}\label{TM:sec-low}

\begin{theorem}[The time to absorption from the stationary hit state]\label{TM:abs-low}
Assume (T6), keep mode, and the product form (App.~\ref{PF:sec}). Let $X$ and $Y$ start as in (Q3), and let $(p,\rho)=(p_{\mathsf W},r_{\mathsf W})$ of
Theorem~\ref{SH:thm-keep}, by Corollary~\ref{SH:cor}\,(a), whose proof in App.~\ref{SH:sec} rests on the product
form and on the supporting lemmas proved there.
Then for all $t,s\ge0$
\[
P(T_{\rm trap}\le t)\le p+\rho\,(t+s)+\exp\{-\nu(1-e^{-s/\bar z})\},
\]
\[
E[T_{\rm trap}]\ge\sup_{s\ge0}\frac{\big(1-p-\rho s-e^{-\nu(1-e^{-s/\bar z})}\big)_+^2}{2\rho}.
\]
\end{theorem}
\begin{proof}
Fix $t,s$. Let $\mathcal G$ be the event of (Q3) with $t+s$ in place of $t$: up to $t+s$ every follow-up admitted by
$X$ hits, no send is blocked, no request waits, and $X$ has the events of $Y$. By (Q3),
$P(\mathcal G^c)\le p+\rho(t+s)$. Let $\mathcal E$ be the event that $Y$ sends a follow-up at some time $u\in(t,t+s]$.
On $\mathcal G\cap\mathcal E$: $X$ has the events of $Y$ up to $t+s$, so $X$ sends that follow-up at $u$; no request
waits, so it is admitted at $u$; every follow-up admitted up to $t+s$ hits, so it hits; so $T_{\rm trap}\ge u>t$.
Hence $P(T_{\rm trap}\le t)\le P(\mathcal G^c)+P(\mathcal E^c)$. In $Y$ every tool call ends with the send of a
follow-up (a tool call after turn $k$ exists only if the session continues). $Y$ is stationary under $\pi$ (Q4), so at
time $t$ the number $I$ of tool calls in progress is Poisson($\nu$) and their residuals are i.i.d.\
$\mathrm{Exp}(\bar z)$, independent of $I$. $\mathcal E^c$ implies that none of them ends in $(t,t+s]$:
$P(\mathcal E^c)\le E[(e^{-s/\bar z})^I]=\exp\{-\nu(1-e^{-s/\bar z})\}$. For the mean, with
$e_s:=\exp\{-\nu(1-e^{-s/\bar z})\}$, $E[T_{\rm trap}]=\int_0^\infty P(T_{\rm trap}>t)\,dt\ge\int_0^\infty(1-p-\rho
s-e_s-\rho t)_+\,dt=(1-p-\rho s-e_s)_+^2/(2\rho)$; take the supremum over $s$.
\end{proof}

\begin{remark}[What Theorem~\ref{TM:abs-low} adds]
Theorem~\ref{SH:thm-keep} bounds the first miss. Through the \emph{statement} of
Corollary~\ref{SH:cor}\,(a) the form above holds for $T_{\rm trap}$ with $(p_{\mathsf W},r_{\mathsf W})$, which makes the values of
Table~\ref{TM:tab-a} non-trivial at 300{,}000 tokens. The bound still goes through the first miss (on $\mathcal G$ no
follow-up misses up to $t+s$).
\end{remark}

\begin{table*}[t]\centering\small
\caption{Lower bounds without a burst, 300{,}000 tokens, keep mode, unit-rate processor sharing
(Theorem~\ref{TM:abs-low} with the constants of Theorem~\ref{SH:thm-keep}).}\label{TM:tab-a}
\begin{tabular}{@{}lrr@{}}\toprule
& $1.35\,\lref$ & $1.65\,\lref$\\\midrule
$P(T_{\rm trap}>8{,}700\,\mathrm s)\ge$ & \num{TMLOWP135} & \num{TMLOWP165}\\
$E[T_{\rm trap}]\ge$ & \num{TMLOWH135}\,h & \num{TMLOWH165}\,h\\
\bottomrule\end{tabular}
\end{table*}

\subsection{Tool calls in progress}
Lemma~\ref{TT:lemT} is used in the proof of Lemma~\ref{BU:lem-tool}.

\paragraph{Notation.} $\Wmax$, $c_{\min}$, $R_{\max}=\lfloor\poolM/e_{\min}\rfloor$, $\bar z=EZ$, $\outreq$,
$n_{\rm tool}$, $L_c$, $\Gamma_c=L_c+Z_c$, $\mathcal C$, $\mathcal C_0$, $\sigma_0$, $\Pi_\tau$, $V(t_0)$, the events
$\mathcal T_{t_0}$, $\mathcal B_{t_0}$ and the filtration $(\mathcal F_t)$ are those of App.~\ref{app:model}; $c^h_1=c^m_1$
and $c^h_k\le c^m_k$. $t_n$ is the time of the $n$-th event and $x_n$ the event state after it ($x_0$ the initial
state); $e(t)=\max\{n:t_n\le t\}$, so $X(t)=x_{e(t)}$, and an event at a time $>t$ has index $>e(t)$.

$\mathcal A=\sigma(\Pi_0)$ is the $\sigma$-algebra of the fresh arrivals of all times (epochs and turn counts).

\begin{lemma}[Tool calls in progress]\label{TT:lemT}
Assume (K$_{\rm fm}$), (C), (R), (Hi); either mode. Let $0\le t_s\le a\le b$ be deterministic and
$N^{**}(t_s;a,b)=\#\{c\in\mathcal C\setminus\mathcal C_0:\ t_s<L_c\le b,\ \Gamma_c\ge a\}$. For every $\vartheta\ge0$,
almost surely,
\begin{multline*}
E\big[e^{\vartheta N^{**}(t_s;a,b)}\,\big|\,\mathcal F_{t_s}\vee\mathcal A\big]\\
\le\exp\Big\{(e^\vartheta-1)\Big(R_{\max}+\frac{\muhi(\bar z+b-a)}{c_{\min}}\Big)\Big\}.
\end{multline*}
The conditioning is on the history up to $t_s$ and on all fresh arrivals, past and future.
\end{lemma}

\begin{proof}[Proof of Lemma~\ref{TT:lemT}]
\emph{Step 1 (the compensator).} Let $\bar G_\ge(u)=P(Z\ge u)$. On every locally finite path
\begin{multline}\label{TT:eq-T1}
\Sigma:=\sum_{c\notin\mathcal C_0:\ t_s<L_c\le b}\bar G_\ge\big((a-L_c)^+\big)\\
\le R_{\max}+\frac{\muhi(\bar z+b-a)}{c_{\min}}=:C(a,b).
\end{multline}
For $z\ge0$, $z\ge(a-L)^+$ iff $L\ge a-z$, so by Tonelli $\Sigma=\int\#\{c\notin\mathcal C_0:t_s<L_c\le b,\ L_c\ge
a-z\}\,P_Z(dz)$. Distinct tool calls $c\notin\mathcal C_0$ start at distinct completions, so the integrand is at most
the number of completions in $[a-z,b]\cap(t_s,b]$. If $a-z\le t_s$ this window is $(t_s,b]$, of length $\le b-a+z$,
and Lemma~\ref{A:UI-LemC} (in theorem units by Lemma~\ref{A:FM-LemC0}; it holds under (Hi) on every path) bounds the
count by $R_{\max}+\muhi(b-a+z)/c_{\min}$. If $a-z>t_s$, apply the same lemma on $(a-z-\epsilon,b]$ and let
$\epsilon\downarrow0$. Integrate against $P_Z$.

\emph{Step 2 (a martingale indexed by events).} For $n\ge1$, if the $n$-th event is the completion of $(j,k)$ with
$k<T_j$, let $c_n=(j,k)$ (so $L_{c_n}=t_n$); otherwise $c_n$ is undefined. Put
$I_n=\mathbf 1\{c_n\text{ defined},\ t_s<t_n\le b,\ Z_{c_n}\ge a-t_n\}$,
$p_n=\mathbf 1\{c_n\text{ defined},\ t_s<t_n\le b\}\bar G_\ge((a-t_n)^+)$, $a_\vartheta=e^\vartheta-1$, $D_0=1$ and
$D_n=\prod_{m\le n}e^{\vartheta I_m}/(1+a_\vartheta p_m)$. On locally finite paths $N^{**}(t_s;a,b)=\sum_nI_n$ and
$\sum_np_n=\Sigma$. We show
for $n\ge1$ and $\mathcal E\in\mathcal F_{t_s}\vee\mathcal A$,
\begin{equation}\label{TT:eq-T2}
E[\mathbf 1_{\mathcal E}D_n]=E[\mathbf 1_{\mathcal E}D_{n-1}].
\end{equation}
As $e^{\vartheta I}=1+a_\vartheta I$ for $I\in\{0,1\}$, $D_n-D_{n-1}=F_n(I_n-p_n)$ with
$F_n=a_\vartheta D_{n-1}/(1+a_\vartheta p_n)\in[0,a_\vartheta e^{\vartheta(n-1)}]$. An event starts at most one tool call,
so by dominated convergence (\ref{TT:eq-T2}) follows from: for every $c\in\mathcal C\setminus\mathcal C_0$, with
$Q=\{c_n=c,\ t_n>t_s\}$,
\begin{multline}\label{TT:eq-T3}
E\big[\mathbf 1_{\mathcal E}F_n\mathbf 1_Q\mathbf 1\{t_n\le b\}\\
\times\big(\mathbf 1\{Z_c\ge a-t_n\}-\bar G_\ge((a-t_n)^+)\big)\big]=0.
\end{multline}
Let $Y'$ be the process built from the same data with $Z_c$ replaced by $+\infty$, and $\mathcal K^c$ the completed
$\sigma$-algebra of all driving data other than $Z_c$ (the server's $U$ included); primes denote quantities of $Y'$. By
Lemma~\ref{A:T1-PathMeas}(a) the path of $Y'$ is $\mathcal K^c$-measurable.
($\alpha$) $\{c_n=c\}=\{c'_n=c\}$, and on it the first $n$ events of $X$ and $Y'$ coincide. If $c$ starts in $X$ at
event $n$, none of the first $n$ events ends $c$, so they coincide by Lemma~\ref{A:T1-LemG}(i). Conversely, if $c$
starts in $Y'$ at event $n$, then $L_c=L'_c<\infty$ by Lemma~\ref{A:FM-LemS}, so $c$ starts in $X$ at some event, and by
the first part at event $n$.
($\beta$) On $\{c_n=c\}$, $t_n=t'_n$ and $F_n=F'_n$: $F_n$ is a function of the first $n$ events and of $I_m$, $m<n$,
and $c_m\ne c$ for $m<n$. So $F'_n$, $t'_n$ and $Q'=\{c'_n=c,t'_n>t_s\}=Q$ are $\mathcal K^c$-measurable.
($\gamma$) There is $B\in\mathcal K^c$ with $\mathcal E\cap Q=B\cap Q$ up to a null set. The class of such $\mathcal E$
is a $\sigma$-algebra, so it suffices to treat generators. $\mathcal A\subseteq\mathcal K^c$. $\mathcal F_{t_s}$ is
generated by $\mathcal K^c$-measurable data and by the path of $X$ up to $t_s$; on $Q$, $L_c>t_s$, so by
Lemma~\ref{A:ST-N} that path equals the path of $Y'$ up to $t_s$.
So the left side of (\ref{TT:eq-T3}) is $E[\Phi(\mathbf 1\{Z_c\ge a-t'_n\}-\bar G_\ge((a-t'_n)^+))]$ with $\Phi$ bounded
and $\mathcal K^c$-measurable. $Z_c$ is independent of $\mathcal K^c$ with law $P_Z$ (Definition~\ref{A:modelK};
$c\notin\mathcal C_0$), so by Fubini it is $E[\Phi g(t'_n)]$ with $g(u)=P(Z\ge a-u)-\bar G_\ge((a-u)^+)=0$, as $Z\ge0$.

\emph{Step 3.} By (\ref{TT:eq-T2}), $E[\mathbf 1_{\mathcal E}D_n]=P(\mathcal E)$. As $1+x\le e^x$ and by
(\ref{TT:eq-T1}), $e^{\vartheta\sum_{m\le n}I_m}\le D_ne^{a_\vartheta C(a,b)}$ off the null set of paths that are not
locally finite (Lemma~\ref{A:LL-FactLF}). So $E[\mathbf 1_{\mathcal E}e^{\vartheta\sum_{m\le n}I_m}]\le
e^{a_\vartheta C(a,b)}P(\mathcal E)$; let $n\to\infty$ (monotone convergence).
\end{proof}

\input{sections/lean/appBurst}
\subsection{Numbers in the calibrated model}\label{TM:sec-num}

The inputs are those of the calibrated model (App.~\ref{CN:numbers}): unit-rate server, $\bar z=5$\,s, sizes
$e_k=x_k$ growing by $g=650$ tokens per turn, pool 300{,}000 tokens, rates $1.35$ and $1.65\,\lref$, a burst of 200
sessions within 60\,s. The constants of Theorem~\ref{SH:thm-keep} at 300{,}000 tokens, keep mode, stationary start,
bounded in App.~\ref{SH:sec-rig}, are $(p_{\mathsf W},r_{\mathsf W})=(\num{TMSHP135},\,\num{TMSHR135}/\mathrm s)$ at $1.35\,\lref$ and
$(\num{TMSHP165},\,\num{TMSHR165}/\mathrm s)$ at $1.65\,\lref$. Lower bounds are rounded down, upper bounds up. These
are model numbers, not engine numbers.

\subsection{What is not proved}\label{TM:sec-not}

\begin{enumerate}[leftmargin=*,itemsep=1pt]
\item \emph{An upper bound of useful size on the time to absorption after the tests' burst, outside
$\mathfrak S(1)$, and a time by which the misses start.} Proved, for blind servers of total rate at most one, under (T9$^+$): $T_{\rm trap}\le\max(t_b+w,\sigma_0)$ with
probability at least \num{BUTGT90} after \num{BUNK142W0R135T90} sessions at one instant or \num{BUNK142W60R135T90}
within a minute at $\num{BURATE135}\,\lref$ (Theorem~\ref{BU:thm}). At the tests' burst the same holds, with probability at least
\num{BUWTPO135} at $\num{BURATE135}\,\lref$ and \num{BUWTPO165} at $\num{BURATE165}\,\lref$ for the servers of
$\mathfrak S_{\rm ord}(1)$, and at least \num{BUWTPA135} and \num{BUWTPA165} for those of $\mathfrak S(1)$
(Theorem~\ref{BU:W-thm}, which defines both classes); for any other server no proved bound is of useful size.
\begin{conjecture}[Persistence after a burst]\label{TM:persist}
In the calibrated model under unit-rate processor sharing, keep mode, 300{,}000 tokens and $r\in\{1.35,1.65\}$: from the
hit state, a burst of 200 sessions in 60\,s with turn counts of the law of $T$ gives $T_{\rm trap}\le t_b+300$\,s with
probability at least $0.99$. More generally, for $r>1$: there are $N_0(r,\poolM)$ linear in $\poolM$, a time $t_0$
free of $\poolM$ and $\epsilon(v)\to0$ such that at every stopping time $\sigma$ at which at least $N_0+v$ sessions are
outstanding, $P(T_{\rm trap}\le\sigma+t_0\mid\mathcal F_\sigma)\ge1-\epsilon(v)$. (For $r>1$ in keep mode
$T_{\rm trap}<\infty$ almost surely from every state, Theorem~\ref{thm:threshold-full}\,(ii)(a), so the content is the
time $\sigma+t_0$; for $r<1$ the statement is false and is not made.)
\end{conjecture}
\item \emph{A lower bound on $T_{\rm trap}$ beyond the first-miss route.} Theorem~\ref{TM:abs-low} goes through the
first miss; the hit state survives isolated misses. No proof bounds the time from the first miss to absorption.
\item \emph{Servers that read turn counts, and bursts of given turn counts:} Theorem~\ref{BU:thm}\,(b) does not
cover them (Remark~\ref{BU:rem-not}), nor does Theorem~\ref{BU:W-thm}.
\item \emph{Scope.} Every statement is about \modelK: unit-rate processor sharing for App.~\ref{TM:sec-low};
blind servers of total rate at most one with typical bursts and (T9$^+$) for Theorem~\ref{BU:thm}\,(b); every server for Theorem~\ref{BU:thm}\,(a);
the classes $\mathfrak S(1)$ and $\mathfrak S_{\rm ord}(1)$ for Theorem~\ref{BU:W-thm};
the calibrated model at the pool of App.~\ref{BU:sec} for all three; exponential tool times; keep mode. The
calibration fits two cost constants and is not an engine measurement. The constants of Theorem~\ref{SH:thm-keep}
rest also on the product form.
\end{enumerate}

%% file: sections/lean/appTimeSH.tex
\providecommand{\supp}[1]{S.??}
\providecommand{\psref}[1]{\ifcsname r@#1\endcsname\ref{#1}\else\ref{#1}\fi}
\subsection{Sharper bounds: the first eviction of a live item, by upward crossings}\label{SH:sec}

\emph{Supporting results used below.} The proofs in this section build on the following results proved in App.~\ref{app:life}: the product form (Theorem~\ref{PF:thm-A}, Corollaries~\ref{PF:cor-A1}
and~\ref{PF:cor-A2}), Theorems~\ref{D:LT-ThmL2a} and~\ref{D:LT-ThmL2b}, Lemmas~\ref{D:LT-Lem40},
\ref{D:LT-Lem43} and~\ref{D:LT-Lem44}, Corollary~\ref{D:LT-Cor51}, item~\ref{D:LT-FactPF} with
Sec.~\ref{D:LT-sec4}, and Lemma~\ref{OV:lem-order} of Sec.~\ref{OV:sec}. The numbers of
Sec.~\ref{TM:sec-num} also use the bounds on the constants of Sec.~\ref{SH:sec-rig}.

Theorem~\ref{D:LT-ThmL2} bounds the time to the first miss by counting, in the all-hit network $Y$, every completion
whose follow-up fails a sufficient hit certificate. This sub-section finds where it loses and removes two of the three losses. First, the
certificate is replaced by the event itself: until an item that a present session still needs is evicted, the cached
system is the all-hit network, and the first such eviction is the first time that one functional of $Y$ exceeds the
pool, the \emph{contexts in progress} in free mode and the \emph{working set since the start of the oldest tool call} in
keep mode (Lemma~\ref{SH:lem-id}). Second, the count of all sends that find the functional above the pool is replaced
by the count of its upward crossings of the pool, the first of which is the event. The stationary law of both
functionals is explicit: for the contexts in progress it is read off the product form (App.~\ref{D:LT-FactPF}), and for
the working set it needs the ages of the tool calls in progress and the sessions that ended a short time ago, which the
same product form gives when it is applied to the network with a record of them (Lemma~\ref{SH:lem-aug}); both are
proved in App.~\ref{PF:sec} (Corollaries~\ref{PF:cor-A1} and~\ref{PF:cor-A2}). The bound in keep mode
(Theorem~\ref{SH:thm-keep}, Table~\ref{SH:tab}) has proved upper-bound constants, with every cut and rounding
bounded (Sec.~\ref{SH:sec-rig}). It bounds at once the first eviction of a live item, the first miss and the first blocked
send, hence every growth of the outstanding requests. It starts from the stationary all-hit state, and it ends at the first eviction: the time
from the first miss to the first blocked send, which in the simulations is the longer part of the life of the state
with hits on the 300{,}000-token pool, is not bounded here (Remark~\ref{SH:rem-not}).

\paragraph{Setting and definitions.} The setting is that of App.~\ref{D:LT-sec4}: \modelK{} with Poisson arrivals,
exponential tool times, no bursts, sizes and costs by turn index (D), the unit-rate processor-sharing server with
greedy FCFS admission (PS), and $\rhoh<1$; $Y$ is the all-hit network on the same driving data, $\pi$ its stationary
law (App.~\ref{D:LT-FactPF}), with the server part $A^0$, the tool-class counts $I_k$ and the weights $p_k$, $\nu_k$ as
there, and $\tau_{\rm miss}$, $\tau_{\rm blk}$, $\tau_{\rm bl}(b)$ are as in App.~\ref{OV:sec}. An idle item of $X$ is
\emph{live} if its session is present (in a tool call, or with a waiting follow-up); $\tau_{\rm ev}$ is the time of
the first admission at which a live item is evicted. A follow-up misses only if its session's item, which is live from
its insertion (or from time~0) to the follow-up's admission, was evicted at an earlier admission; so, the eviction
coming earlier in the event order,
\begin{equation}\label{SH:eq-order}
\tau_{\rm miss}\ge\tau_{\rm ev}.
\end{equation}
Write $\tau_1:=\min(\tau_{\rm ev},\tau_{\rm miss},\tau_{\rm blk})$, and, for a random variable $V$ and numbers
$a>b\ge0$, $\Pi_V(a,b):=P(\poolM-a<V\le\poolM-b)$.
For $t\ge0$ define, in the state $Y(t)$:
\begin{itemize}[leftmargin=*, itemsep=1pt]
\item $\mathsf O(t)$, the \emph{outstanding context}: the sum of the reservations $e$ of the requests at the server;
\item $\mathsf C(t)$, the \emph{contexts in progress}: $\mathsf O(t)$ plus the items $x$ of the sessions in a tool call
(a session in the tool call after its turn $k$ holds $x_k$);
\item $\mathsf W(t)$, the \emph{working set since the start of the oldest tool call}: if some session is in a tool
call, $\mathsf C(t)$ plus the final items $x_{T_j}$ of the sessions $j$ that ended at a time in
$(L_{\rm old}(t),t]$, where $L_{\rm old}(t)$ is the start of the oldest tool call in progress in $Y(t)$; and
$\mathsf W(t)=\mathsf O(t)$ if no session is in a tool call.
\end{itemize}
For $\mathsf W$ a tool call in progress at time~0 needs a start and the sessions that ended before time~0 a record:
each tool call in progress at time~0 is given an \emph{age} $a\ge0$ (its start is $-a$), and a finite set of sessions
that ended before time~0, with their end times and final items, is given; Lemma~\ref{SH:lem-id} holds for every such
choice, and Theorem~\ref{SH:thm-keep} makes the stationary one. So $\mathsf O\le\mathsf C\le\mathsf W$. Let
$\tau_{\mathsf O}$, $\tau_{\mathsf C}$, $\tau_{\mathsf W}$ be the first times $t\ge0$ at which $\mathsf O(t)$,
$\mathsf C(t)$, $\mathsf W(t)$ exceed $\poolM$ ($\tau_{\mathsf O}$ is the first (B1) event of $Y$ of
App.~\ref{D:LT-sec4} when $\mathsf O(0)\le\poolM$).

\begin{lemma}[The first eviction of a live item is a first passage of the all-hit network; almost
surely]\label{SH:lem-id}
Let $X$ and $Y$ start from the empty state, or from the stationary all-hit state of Theorem~\ref{D:LT-ThmL2a} on the
event $F$ of that theorem, on the same driving data.
\begin{enumerate}[label=(\alph*), leftmargin=*, itemsep=1pt]
\item \emph{The three functionals move up only at sends.} At a completion none of $\mathsf O$, $\mathsf C$, $\mathsf W$
increases. At an arrival each increases by $e_1$. At the end of the tool call after a turn $k$, $\mathsf O$ increases
by $e_{k+1}$, $\mathsf C$ by $e_{k+1}-x_k$, and $\mathsf W$ by at most $e_{k+1}-x_k$.
\item \emph{Free mode.} Almost surely $\min(\tau_{\rm ev},\tau_{\rm blk})=\tau_{\mathsf C}$: before $\tau_{\mathsf C}$
the events of $X$ are those of $Y$, no item is evicted, no send is blocked and every follow-up hits; and if
$\tau_{\mathsf C}<\infty$ it is the time of a send at which $X$ has a blocked send or evicts an item.
\item \emph{Keep mode.} Almost surely $\min(\tau_{\rm ev},\tau_{\rm blk})\ge\tau_{\mathsf W}$, for every choice of the
ages and of the record, and whatever the recency order among the items of the sessions in a tool call at time~0, provided that an item of a recorded session is more recent than the item of a tool call in progress at time~0 exactly when the session ended after that tool call began (vacuous if $X$ starts without recorded items). Before
$\min(\tau_{\rm ev},\tau_{\rm blk})$ the events of $X$ are those of $Y$ and every follow-up hits. There is equality,
$\min(\tau_{\rm ev},\tau_{\rm blk})=\tau_{\mathsf W}$, from the empty state, and from the stationary all-hit state when
$X$ also starts with the items of the recorded sessions that ended in $(L_{\rm old}(0),0]$, all items in the recency
order of their ages, on the event $\{\mathsf W(0)\le\poolM\}$.
\end{enumerate}
In both modes, by~\eqref{SH:eq-order}, $\min(\tau_{\rm ev},\tau_{\rm miss},\tau_{\rm blk})=\min(\tau_{\rm ev},
\tau_{\rm blk})$.
\end{lemma}
\begin{proof}
(a) A completion of a non-final turn $k$ replaces the reservation $e_k$ by the item $x_k\le e_k$ (H2): $\mathsf O$
falls by $e_k$ and $\mathsf C$ by $e_k-x_k$; if a tool call was in progress, $L_{\rm old}$ does not change and
$\mathsf W$ falls by $e_k-x_k$, and if none was, then $\mathsf W$ goes from $\mathsf O$ to $\mathsf C$, with an empty
set of ended sessions since the start of the new tool call, so it falls by $e_k-x_k$ again. A completion of a final
turn removes $e_k$ from $\mathsf O$ and $\mathsf C$; $\mathsf W$ loses $e_k$ and, if a tool call is in progress, gains
$x_k\le e_k$. An arrival adds $e_1$ to each and does not change $L_{\rm old}$. The end of the tool call of a session
$j$ after its turn $k$ adds $e_{k+1}$ to $\mathsf O$ and replaces $x_k$ by $e_{k+1}$ in $\mathsf C$; in $\mathsf W$ it
does the same and, if $j$'s tool call was the oldest, it removes the ended sessions between the start of $j$'s tool
call and the start of the oldest remaining one (all of them if none remains).

(b), (c): \emph{agreement before the deviation.} Let $\mathcal N_0$ be the null set of the proof of
Lemma~\ref{OV:lem-order}, and fix a path off it, on $F$ for the stationary start. Call \emph{deviation} the first
event, in the event order, that is a blocked send of $X$ or an admission of $X$ at which a live item is evicted; its
time is $\min(\tau_{\rm ev},\tau_{\rm blk})$. Before the deviation no send is blocked and, by~\eqref{SH:eq-order} and
the sentence before it, every follow-up admitted hits. So the induction of the proof of Lemma~\ref{OV:lem-order}
applies up to the deviation: the events of $X$ and $Y$ are the same, after each of them $X$ and $Y$ have the same
running requests with the same owed works and the same tool calls, and nothing waits in $X$ unless the event is a
send, which is then admitted at its own time. In particular every admission before the deviation, and the deviation
itself, is at a send (an eviction happens at an admission, and before the first blocked send every admission is at a
send). Let the deviation be at the send of a request $q$ at time $u$; write $\mathrm{Run}$ for the requests running
just before $u$, the requests at the server of $Y$.

\emph{The deviation is a passage.} If the send is blocked, then $\sum_{\rm Run}e+e_q>\poolM$ (nothing waits), that
is, $\mathsf O(u)>\poolM$, so $\mathsf C(u)>\poolM$ and $\mathsf W(u)>\poolM$. Otherwise $q$ is admitted and the item
of a session $i$ in a tool call is evicted (nothing waits, so a live item is the item of a session in a tool call; $i$
is not $q$'s session, whose item is removed by its hit). By LRU every idle item less recent than $i$'s is evicted
before it, and the eviction is needed:
\begin{equation}\label{SH:eq-ev}
\textstyle\sum_{\rm Run}e+e_q+\sum_{\mathcal I_i}x+x_i>\poolM,
\end{equation}
where $\mathcal I_i$ is the set of idle items more recent than $i$'s, other than the item of $q$'s session. In free
mode every idle item belongs to a session in a tool call (the start has no other idle item, and final turns insert
none), so the left side of~\eqref{SH:eq-ev} is at most the sum of $e$ over the server of $Y(u)$ plus the sum of $x$
over the sessions in a tool call in $Y(u)$: $\mathsf C(u)>\poolM$. In keep mode $\mathcal I_i$ contains items of
sessions in a tool call in $Y(u)$, which $\mathsf C(u)$ counts, and items of ended sessions that are more recent than
$i$'s. If $i$'s tool call started at an event of the process, at a time $L_i>0$, these sessions ended in $(L_i,u]$,
and $L_{\rm old}(u)\le L_i$ because $i$ is in a tool call in $Y(u)$. If $i$'s tool call was in progress at time~0,
then $L_{\rm old}(u)\le0$, and these sessions ended in $(0,u]$ or are recorded sessions whose items $X$ was started
with, more recent than $i$'s, hence ended in $(L_{\rm old}(0),0]$ and after the start of $i$'s tool call. In every
case they ended in $(L_{\rm old}(u),u]$, each session holds one item, and the left side of~\eqref{SH:eq-ev} is at most
$\mathsf W(u)$: $\mathsf W(u)>\poolM$. So $\tau_{\mathsf C}\le u$ in free mode and $\tau_{\mathsf W}\le u$ in keep
mode, which is the inequality $\ge$ of (b) and (c).

\emph{A passage is a deviation.} Suppose the functional of the mode first exceeds $\poolM$ at a time $u>0$ and no
deviation comes before; by (a), $u$ is the time of the send of some $q$. If the send is blocked, it is a deviation.
Otherwise $q$ is admitted, and after its admission the pool must hold $\sum_{\rm Run}e+e_q$ and the idle items that
are not evicted. Free mode: the idle items are those of the sessions in a tool call in $Y(u)$, none was evicted
before, and their sum with $\sum_{\rm Run}e+e_q$ is $\mathsf C(u)>\poolM$; so an item is evicted, and it is live. Keep
mode, with the start of the last sentence of (c): if no session is in a tool call in $Y(u)$, then
$\mathsf W(u)=\mathsf O(u)>\poolM$ and the send is blocked; otherwise let $i_1$ be the session whose tool call is the
oldest in $Y(u)$. Every item inserted after $i_1$'s (and every recorded item of the start more recent than $i_1$'s)
that was not removed by its own session's admission is still resident: it could only have been evicted at an earlier
admission, during $i_1$'s tool call, and LRU would have evicted $i_1$'s older item first, which is a deviation. So the
pool holds, besides older items, exactly the objects that $\mathsf W(u)$ sums, and $\mathsf W(u)>\poolM$: the eviction
at the admission of $q$, in increasing recency, cannot stop before it has evicted $i_1$'s item. In both cases $u$ is
the time of a deviation, which gives the equalities. On $F$, $\mathsf C(0)\le\poolM$, so $\tau_{\mathsf C}>0$; and
$\tau_{\mathsf W}=0$ only if $\mathsf W(0)>\poolM$.
\end{proof}

By (a) of the lemma and right-continuity, each first-passage time is preceded by, or is, an upward crossing: for
$\Phi\in\{\mathsf O,\mathsf C,\mathsf W\}$,
\begin{equation}\label{SH:eq-count}
\begin{aligned}
\{\tau_\Phi\le t\}\subseteq{}&\{\Phi(0)>\poolM\}\cup\{\text{a send at some }u\in(0,t]\\
&\qquad\text{with }\Phi(u^-)\le\poolM<\Phi(u)\}.
\end{aligned}
\end{equation}
Under $\pi$ write $C^0:=A^0+\sum_kI_kx_k$ for the contexts in progress; its tail $P(C^0>\poolM)$ is the $p_F$ of
Theorem~\ref{D:LT-ThmL2}.

\paragraph{The network with a record.} For keep mode the law of $\mathsf W$ under stationarity involves the ages of
the tool calls in progress and the sessions that ended during the oldest of them, which are not in the state of
$Y^{\mathbb M}$. We put them in the state. Fix $\delta>0$, an integer $m\ge1$ and $U=m\delta$; the \emph{bins} are
$B_b=[(b-1)\delta,b\delta)$ for $b\le m$ and $B_{m+1}=[U,\infty)$. The network $\mathcal N=\mathcal N_{\delta,m}$ is
$Y^{\mathbb M}$ (App.~\ref{D:LT-sec4}) with two kinds of book-keeping, neither of which changes the motion of the
sessions:
\begin{itemize}[leftmargin=*, itemsep=1pt]
\item \emph{age stages.} When a turn $k$ completes and the session continues, the length $Z$ of its tool call is drawn
($\mathrm{Exp}(\bar z)$), and with it the bin $b$ with $Z\in B_b$; the session then passes through the classes
$(k,b,1),\dots,(k,b,b)$: it stays $\delta$ in each $(k,b,s)$ with $s<b$ and $Z-(b-1)\delta$ in $(k,b,b)$, and then
sends turn $k+1$. In class $(k,b,s)$ its tool call has an age in $B_s$; $s$ is its \emph{age stage}.
\item \emph{the record.} When a session ends after its turn $k$ it becomes a \emph{recorded session} and passes
through the classes $R_{k,1},\dots,R_{k,m}$, staying $\delta$ in each, and is then forgotten. A recorded session in
$R_{k,g}$ ended between $(g-1)\delta$ and $g\delta$ ago.
\end{itemize}

\begin{lemma}[The network with a record; its product form is proved in App.~\ref{PF:sec}
(Corollary~\ref{PF:cor-A2})]\label{SH:lem-aug} Assume $\rhoh<1$. (i) $\mathcal N$ is a network of the form of
Theorem~\ref{PF:thm-A}(a) (Section~\ref{PF:sec}), with a processor-sharing node for each class $P_k$ of
App.~\ref{D:LT-FactPF} and the classes $(k,b,s)$ and $R_{k,g}$ served as infinite-server nodes.
(ii) The following law $\hat\pi$ is stationary for $\mathcal N$ (the state containing the residual work of every
request at the server and the residual stay of every session in its stage): the server part is as in (a) of
App.~\ref{D:LT-FactPF}; independently, the numbers of sessions in the classes $(k,b,s)$ and $R_{k,g}$ are independent
Poisson variables with means $\lambda G_{k+1}P(Z\in B_b)\,d_{b,s}$ and $\lambda(G_k-G_{k+1})\delta$, where $d_{b,s}$ is
the mean stay in the stage ($\delta$ for $s<b$, $E[Z-(b-1)\delta\mid Z\in B_b]$ for $s=b$) and $G_{K+1}=0$; and the
residual stays are independent, each with the stationary residual law of its stage. (iii) Equivalently, under $\hat\pi$:
the sessions in tool calls are $I\sim\mathrm{Poisson}(\nu)$ in number, with i.i.d.\ tool classes
($k$ with probability $\nu_k/\nu$), and each of them is in the state of a tool call of age $a$ and residual tool time
$\zeta$, with $(a,\zeta)$ i.i.d.\ $\mathrm{Exp}(\bar z)$ pairs of independent variables (the total length $a+\zeta$
fixes the bin, $a$ the age stage and the residual stay in it); the recorded sessions are the points of a Poisson
process of rate $\lambda$ on the age interval $(0,U)$, with i.i.d.\ final turns of the law of $T$, read on the grid
(the point of age $y$ is in stage $\lceil y/\delta\rceil$, with residual stay $\lceil y/\delta\rceil\delta-y$); and the
server part, the tool part and the record are independent. (iv) The sessions of $\mathcal N$ (server customers with
their classes and residual works, sessions in tool calls with their tool classes and residual tool times), started
from $\hat\pi$, are $Y^{\mathbb M}$ started from $\pi$.
\end{lemma}
\begin{proof}
(i) As in the mapping of App.~\ref{D:LT-FactPF}: the classes $P_k$ are the processor-sharing nodes of
Theorem~\ref{PF:thm-A}(a) with the deterministic works $c_k$, and every other class $c$ is an infinite-server node whose
stay is a workload with mean $d_c<\infty$ and no atom at~0 (last sentence of (ii)), so that (N1) to (N3) of
Section~\ref{PF:sec} hold. Routing: $p_{0P_1}=1$;
$p_{P_k,(k,b,1)}=(G_{k+1}/G_k)P(Z\in B_b)$; $p_{P_k,R_{k,1}}=1-G_{k+1}/G_k$; $(k,b,s)\to(k,b,s+1)$ for $s<b$ and
$(k,b,b)\to P_{k+1}$; $R_{k,g}\to R_{k,g+1}$ for $g<m$ and $R_{k,m}\to0$; all with probability one. The routing
decisions are independent of the workloads: the bin is drawn at the completion, and the
stay in $(k,b,b)$ is then drawn from the law of $Z-(b-1)\delta$ given $Z\in B_b$, so that the length of the tool call
is $\mathrm{Exp}(\bar z)$ and independent of everything else. The traffic equations give $\rho_{P_k}=\lambda G_k$,
$\rho_{(k,b,s)}=\lambda G_{k+1}P(Z\in B_b)$ and $\rho_{R_{k,g}}=\lambda(G_k-G_{k+1})$. (ii) By
Theorem~\ref{PF:thm-A}(a), the product-form law with independent stationary residual workloads is stationary; it is a
probability law if and only if $\rhoh<1$, and it is the stated product: the server part is unchanged, and a book-keeping
class $c$ has a Poisson number with mean $\rho_cd_c$. Every
workload law has a finite mean and no atom at~0. (iii) The record: independent Poisson numbers with mean
$\lambda P(T=k)\delta$ in the cells (final turn $k$, stage $g$), with residual stays uniform on $(0,\delta)$, are the
grid reading of a Poisson process of rate $\lambda$ on $(0,U)$ with i.i.d.\ marks of the law of $T$. The tool part:
take $I$ sessions with i.i.d.\ classes and i.i.d.\ pairs $(a,\zeta)$ as stated; by the colouring theorem their
numbers in the cells are independent Poisson. For a session of tool class $k$, the event that its bin is $b$, its age
stage $s<b$ and its residual stay in the stage lies in $dr$ is $\{a\in s\delta-dr,\ a+\zeta\in B_b\}$, of probability
\begin{align*}
&\tfrac{dr}{\bar z}\,e^{-(s\delta-r)/\bar z}\big(e^{-((b-1)\delta-s\delta+r)/\bar z}\\
&\qquad-e^{-(b\delta-s\delta+r)/\bar z}\big)=\tfrac{dr}{\bar z}\,P(Z\in B_b),
\end{align*}
with $e^{-\infty}=0$ for $b=m+1$: uniform in $r\in(0,\delta)$, of total mass $P(Z\in B_b)\delta/\bar z$, which
multiplied by $\nu_k=\lambda G_{k+1}\bar z$ is the mean of (ii). For $s=b$ the residual stay is $\zeta$ and the event
is $\{\zeta\in dr,\ (b-1)\delta\le a,\ a+r<b\delta\}$, of probability
$\frac{dr}{\bar z}\big(e^{-((b-1)\delta+r)/\bar z}-e^{-b\delta/\bar z}\big)=\frac{dr}{\bar z}P(Z\in B_b)\,
P(Z-(b-1)\delta>r\mid Z\in B_b)$, which is the mean $\rho_{(k,b,b)}d_{b,b}$ times the stationary residual density of
the stage, divided by $\nu_k$. (iv) The book-keeping does not act on the sessions: a recorded session has left, and
the stages of a tool call add up to its length, which is $\mathrm{Exp}(\bar z)$ and independent of the rest; by (iii)
the tool-class counts under $\hat\pi$ are independent $\mathrm{Poisson}(\nu_k)$ with i.i.d.\ $\mathrm{Exp}(\bar z)$
residual tool times, independent of the server part, which is $\pi$ with its tool residuals
(App.~\ref{D:LT-sec4}, starts drawn from $\pi$).
\end{proof}

\begin{lemma}[Rates in the network with a record]\label{SH:lem-rates}
Let $\mathcal N$ start from $\hat\pi$. For a class $c$ of $\mathcal N$ and a bounded measurable $\psi\ge0$ of the
class configuration of the other individuals (the numbers of requests, sessions and recorded sessions in each class,
without the one that moves), the expected sum of $\psi(\text{others})$ over the completions of a stay in class $c$ at
times in $(0,t]$ is $t\rho_cE_{\hat\pi}[\psi]$; over the arrivals in $(0,t]$ it is $t\lambda E_{\hat\pi}[\psi]$.
\end{lemma}
\begin{proof}
The proof of Lemma~\ref{D:LT-Lem43} with three changes. Let $\Xi(\varepsilon)$ be the expected sum for
$t=\varepsilon<\min(c_{\min},\delta)$; by stationarity it suffices to show
$\Xi(\varepsilon)=\varepsilon\rho_cE_{\hat\pi}\psi+o(\varepsilon)$. At time~0 let $r_q$ be the residual work or stay
of the individual $q$ and $K_\varepsilon=\#\{q:r_q\le\varepsilon\}$, over all classes; the rates are at most one, so an
individual present at time~0 completes its work or stay in $(0,\varepsilon]$ only if $r_q\le\varepsilon$. A work or
stay begun in $(0,\varepsilon]$ ends in $(0,\varepsilon]$ only if it is a last stage $(k,b,b)$ of length at most
$\varepsilon$ (works are at least $c_{\min}$ and the other stays are $\delta$), and such a stage begins only at the
completion of an individual counted by $K_\varepsilon$; let $K'_\varepsilon\le K_\varepsilon$ be their number.
(1)~\emph{Main term.} On $\mathcal A=\{K_\varepsilon\le1,\ K'_\varepsilon=0,\ \text{no arrival in }(0,\varepsilon]\}$
at most one completion falls in $(0,\varepsilon]$, the configuration of the others before it is that at time~0, and
the sum equals $\tilde n:=\sum_{q\text{ of class }c}\mathbf 1\{\theta_qr_q\le\varepsilon\}\psi(\text{others at }0)$
with $\theta_q=J$ for a server class and $1$ for a book-keeping class. For a server class
$E_{\hat\pi}\tilde n=\varepsilon\lambda G_kE_{\hat\pi}\psi$ as in step~(3) of that proof. For a book-keeping class,
the number $N_c$ is Poisson with mean $\rho_cd_c$ and independent of the other classes, and the residual stays are
i.i.d.\ with distribution function $H_c(r)=d_c^{-1}\int_0^r(1-F_c)$, $F_c$ the law of the stay; so
$E_{\hat\pi}\tilde n=E[N_c]H_c(\varepsilon)E_{\hat\pi}\psi$ (for a Poisson $N$, $E[Nf(N-1)]=E[N]E[f(N)]$), and
$H_c(\varepsilon)=\varepsilon/d_c+o(\varepsilon)$ because $F_c$ has no atom at~0.
(2)~\emph{Error.} Off $\mathcal A$ the sum and $\tilde n$ are at most $\|\psi\|(K_\varepsilon+K'_\varepsilon)\le2\|\psi\|
K_\varepsilon$, so $|\Xi(\varepsilon)-E\tilde n|\le4\|\psi\|E[K_\varepsilon\mathbf 1_{\mathcal A^c}]$. Given the class
configuration the residuals are independent and each is at most $\varepsilon$ with probability at most
$\varepsilon/d_*$, $d_*$ the least of $c_{\min}$ and the $d_c$ (finitely many classes); so
$E[K_\varepsilon\mathbf 1\{K_\varepsilon\ge2\}]\le E[K_\varepsilon(K_\varepsilon-1)]\le E_{\hat\pi}[N^2]\varepsilon^2/
d_*^2$, with $N$ the number of individuals, which has a finite second moment under $\hat\pi$. The arrivals after~0 are
independent of the state at~0, so $E[K_\varepsilon\mathbf 1\{\text{an arrival in }(0,\varepsilon]\}]\le E_{\hat\pi}[N]
\lambda\varepsilon^2/d_*$. A last stage begun in $(0,\varepsilon]$ has a length drawn at its start, at most
$\varepsilon$ with probability at most $\eta(\varepsilon):=\max_bP(Z-(b-1)\delta\le\varepsilon\mid Z\in B_b)\to0$; so
$P(K_\varepsilon=1,K'_\varepsilon\ge1)\le E[K_\varepsilon]\eta(\varepsilon)=o(\varepsilon)$. Together
$E[K_\varepsilon\mathbf 1_{\mathcal A^c}]=o(\varepsilon)$.
(3)~\emph{Arrivals.} The main term is $\lambda\varepsilon E_{\hat\pi}\psi$ (the first arrival after~0 is independent of
the state at~0), and the error is bounded in the same way. With $t=n\varepsilon$ and $n\to\infty$ the two claims
follow.
\end{proof}

To state the bound, let the following be independent: $A^0$ as above; $I\sim\mathrm{Poisson}(\nu)$; tool classes
$\kappa_1,\kappa_2,\dots$ i.i.d.\ with $P(\kappa=k)=\nu_k/\nu$; ages $a_1,a_2,\dots$ and $Z$, i.i.d.\
$\mathrm{Exp}(\bar z)$; and a Poisson process of rate $\lambda$ on $(0,\infty)$ with i.i.d.\ marks of the law of $T$,
with $\Gamma(y)$ the sum of $x_{T'}$ over its points in $(0,y)$ ($T'$ the mark). Put $a^*:=\max_{i\le I}a_i$ (a
maximum over no index is~0), $a^+:=\max(Z,a^*)$, $C^0=A^0+\sum_{i\le I}x_{\kappa_i}$ and
\begin{gather*}
W^0:=C^0+\Gamma(a^*),\qquad W^0_+:=C^0+\Gamma(a^+),\\
p_{\mathsf W}:=P(W^0>\poolM),\\
r_{\mathsf W}:=\lambda\,\Pi_{W^0}(e_1,0)+\lambda\sum_{k<K}G_{k+1}\Pi_{W^0_+}(e_{k+1},x_k).
\end{gather*} $W^0$ is the stationary working set, and $x_k+W^0_+$ the working set seen by a session
that ends its own tool call.

\begin{theorem}[Keep mode: the first eviction of a live item, miss or blocked send; its product form is proved in App.~\ref{PF:sec}]\label{SH:thm-keep} Assume the
setting above, keep mode, and the product form (App.~\ref{D:LT-FactPF}), which is used for $Y^{\mathbb M}$ and for the
networks $\mathcal N_{\delta,m}$ (Lemma~\ref{SH:lem-aug}). Let $Y$ start from $\pi$ and $X$
from the stationary all-hit state of Theorem~\ref{D:LT-ThmL2a}, with any recency order among the items of the tool calls, and with or
without the items of the sessions of the record that ended since the start of the oldest tool call in progress, inserted in the order of the ages as in Lemma~\ref{SH:lem-id}(c); on the event $\{\mathsf W(0)>\poolM\}$, which contains the event $F^c$ of Theorem~\ref{D:LT-ThmL2a} and on which these items need not fit, let $X$ start from any state, as on $F^c$ in that theorem. Then
for every $t\ge0$
\[P(\tau_1\le t)\le p_{\mathsf W}+r_{\mathsf W}\,t,\qquad
E[\tau_1]\ge\frac{(1-p_{\mathsf W})^2}{2r_{\mathsf W}}.\]
From the empty state, $P(\tau_1\le t)\le r_{\mathsf W}t/\pi(\varnothing)$.
\end{theorem}
\begin{proof}
\emph{Step 1: the stationary process with ages and a record.} Enlarge the probability space by ages $a_j$, i.i.d.\
$\mathrm{Exp}(\bar z)$, one for each tool call in progress at time~0, and by a Poisson process of rate $\lambda$ on
$(0,\infty)$ with i.i.d.\ marks of the law of $T$ (the ages and final turns of sessions that ended before time~0),
independent of each other and of everything else. With these, $\mathsf W$ is defined, and Lemma~\ref{SH:lem-id}(c)
gives $\min(\tau_{\rm ev},\tau_{\rm blk})\ge\tau_{\mathsf W}$ on $\{\mathsf W(0)\le\poolM\}$, off a null set: there
$F$ holds, since $F^c\subseteq\{\mathsf W(0)>\poolM\}$, and the items of the record, if $X$ starts with them, fit with
the others, so that the initial state of $X$ is the one of the lemma. On $\{\mathsf W(0)>\poolM\}$, where $X$ may
start anywhere, we use only $\tau_{\mathsf W}=0$; this event is counted in (E0) below. Fix a grid $(\delta,m)$. The sessions of $Y$, each tool call with its bin and age stage (for a tool call in
progress at~0, those of the age $a_j$ and of the length $a_j+\zeta_j$, $\zeta_j$ its residual), and the sessions
that ended at most $U$ ago with their stages, form a process $\hat Y$. Its state at time~0 has the law $\hat\pi$
(Lemma~\ref{SH:lem-aug}(iii)), and it moves as $\mathcal N_{\delta,m}$, with the continuation drawn at each
completion (Lemma~\ref{D:LT-Lem40}); so every expectation below is that of $\mathcal N_{\delta,m}$ started from
$\hat\pi$, a stationary process. Write $s_{\rm old}(t)$ for the largest age stage of a tool call in progress
($0$ if none), and for $s\ge0$ let $\hat\gamma_s(t)$ and $\check\gamma_s(t)$ be the sums of the final items of the
recorded sessions in stages $g\le s$ and $g\le s-1$. If $1\le s_{\rm old}(t)\le m$, the oldest tool call has an age in
$[(s_{\rm old}-1)\delta,s_{\rm old}\delta)$, so every session that ended in $(L_{\rm old}(t),t]$ is recorded in a
stage $g\le s_{\rm old}$, and every recorded session in a stage $g\le s_{\rm old}-1$ ended in $(L_{\rm old}(t),t]$.
So, with $\check{\mathsf W}(t):=\mathsf C(t)+\check\gamma_{s_{\rm old}(t)}(t)$ and $\hat{\mathsf W}(t):=\mathsf
C(t)+\hat\gamma_{s_{\rm old}(t)}(t)$,
\begin{equation}\label{SH:eq-sand}
\check{\mathsf W}(t)\le\mathsf W(t)\le\hat{\mathsf W}(t)\qquad\text{whenever }s_{\rm old}(t)\le m,
\end{equation}
and $\check{\mathsf W}$, $\hat{\mathsf W}$ and $s_{\rm old}$ are functions of the class configuration of $\hat Y$.

\emph{Step 2: the events to count.} Consider the events
(E0) $s_{\rm old}(0)=m+1$, or $s_{\rm old}(0)\le m$ and $\hat{\mathsf W}(0)>\poolM$;
(E1) a tool call reaches the age $U$ at a time in $(0,t]$ (a completion of a stay in a class $(k,m+1,m)$);
(E2) an arrival at $u\in(0,t]$ with, just before it, $s_{\rm old}\le m$ and $\check{\mathsf W}\le\poolM<\hat{\mathsf W}
+e_1$;
(E3) for some $k<K$ and $b\le m$, the end at $u\in(0,t]$ of a tool call of tool class $k$ in its last stage
$(k,b,b)$ with, just before it, $s_{\rm old}\le m$ and $\check{\mathsf W}\le\poolM<\hat{\mathsf W}+e_{k+1}-x_k$.
We claim that off these events $\tau_{\mathsf W}>t$. Without (E0) and (E1) no tool call in progress during $[0,t]$ is
ever in stage $m+1$, so $s_{\rm old}\le m$ on $[0,t]$ and~\eqref{SH:eq-sand} holds there; in particular
$\mathsf W(0)\le\hat{\mathsf W}(0)\le\poolM$. If $\tau_{\mathsf W}\le t$, then by~\eqref{SH:eq-count} there is a send
at some $u\in(0,t]$ with $\mathsf W(u^-)\le\poolM<\mathsf W(u)$, and by Lemma~\ref{SH:lem-id}(a) $\mathsf W(u)\le
\mathsf W(u^-)+e_1$ at an arrival and $\mathsf W(u)\le\mathsf W(u^-)+e_{k+1}-x_k$ at the end of a tool call of class
$k$, whose last stage is some $(k,b,b)$ with $b\le m$. With~\eqref{SH:eq-sand} at $u^-$ this is (E2) or (E3). So
\[P(\tau_{\mathsf W}\le t)\le P(\mathrm{E0})+E[\#\mathrm{E1}]+E[\#\mathrm{E2}]+E[\#\mathrm{E3}].\]

\emph{Step 3: the rates.} Realise $\hat\pi$ as in Lemma~\ref{SH:lem-aug}(iii), with the variables introduced before
the theorem, the Poisson process cut at $U$. Then $s_{\rm old}=\lceil a^*/\delta\rceil\wedge(m+1)$ with
$a^*=\max_{i\le I}a_i$, and on $\{a^*<U\}$, $\hat{\mathsf W}=C^0+\Gamma(\lceil a^*/\delta\rceil\delta)$ and
$\check{\mathsf W}=C^0+\Gamma((\lceil a^*/\delta\rceil-1)\delta)$, with $C^0=A^0+\sum_{i\le I}x_{\kappa_i}$. So
$P(\mathrm{E0})\le P(a^*\ge U)+P(C^0+\Gamma(a^*+\delta)>\poolM)$ and $P(a^*\ge U)\le\nu e^{-U/\bar z}$. By
Lemma~\ref{SH:lem-rates}: $E[\#\mathrm{E1}]=t\sum_k\lambda G_{k+1}P(Z\ge U)=t\lambda E[T-1]e^{-U/\bar z}$;
$E[\#\mathrm{E2}]=t\lambda P(a^*<U,\ \check{\mathsf W}\le\poolM<\hat{\mathsf W}+e_1)$; and for (E3) the class is
$(k,b,b)$, of rate $\lambda G_{k+1}P(Z\in B_b)$, the ending session holds $x_k$ and is in age stage $b$, and the others
are distributed by $\hat\pi$, so that, summing over $b\le m$ with $b=\lceil Z/\delta\rceil$,
\begin{multline*}
E[\#\mathrm{E3}]=t\lambda\sum_{k<K}G_{k+1}P\big(a^+<U,\\
x_k+C^0+\Gamma((s^+-1)\delta)\le\poolM\\
<e_{k+1}+C^0+\Gamma(s^+\delta)\big),
\end{multline*}
where $s^+=\lceil a^+/\delta\rceil$.

\emph{Step 4: the limit.} Fix $U$ and let $\delta\to0$ along $\delta=U/m$. Almost surely no point of the Poisson
process has age $a^*$ or $a^+$, so $\Gamma(\lceil a^*/\delta\rceil\delta)$ and $\Gamma((\lceil a^*/\delta\rceil-1)
\delta)$ are equal to $\Gamma(a^*)$ for $\delta$ small, and likewise at $a^+$; $\Gamma(a^*+\delta)\to\Gamma(a^*)$. By
dominated convergence the bound of Step~2 tends to at most
\begin{multline*}
(\nu+t\lambda E[T-1])e^{-U/\bar z}+P(W^0>\poolM)\\
+t\lambda\,\Pi_{W^0}(e_1,0)+t\lambda\sum_{k<K}G_{k+1}\Pi_{W^0_+}(e_{k+1},x_k),
\end{multline*}
and $U\to\infty$ gives $p_{\mathsf W}+r_{\mathsf W}t$. With~\eqref{SH:eq-order} this is the first claim; the second
is Corollary~\ref{D:LT-Cor51}. \emph{The empty start.} Let $G_\varnothing$ be the event that no session is present at
time~0, of probability $\pi(\varnothing)$; it is an event of the state of $\hat Y$ at time~0. Given $G_\varnothing$,
$Y$ and $X$ are the processes from the empty state, every tool call starts after time~0, so the sessions recorded at
time~0 never enter $\mathsf W$, and $\mathsf W(0)=0$: (E0) does not occur and $\tau_{\mathsf W}$ is that of the empty
start. The counts of (E1) to (E3) are non-negative, so their expectations given $G_\varnothing$ are at most
$1/\pi(\varnothing)$ times those of Step~3, and the same limit gives $r_{\mathsf W}t/\pi(\varnothing)$.
\end{proof}

\begin{corollary}[The number of outstanding requests, other starts]\label{SH:cor}
In the setting of Theorem~\ref{SH:thm-keep} write $(p,r)$ for $(p_{\mathsf W},r_{\mathsf W})$ in keep mode, and $\tau_1=\min(\tau_{\rm ev},\tau_{\rm miss},\tau_{\rm blk})$.
From the stationary all-hit state, for every $t\ge0$:
\begin{enumerate}[label=(\alph*), leftmargin=*, itemsep=1pt]
\item with probability at least $1-p-rt$, up to time $t$ every follow-up admitted by $X$ hits, no send is blocked, no
request waits, and $X$ has the events of $Y$; in particular $P(\tau_{\rm bl}(b)\le t)\le p+rt$ for every $b\ge1$;
\item for every integer $b\ge1$, the probability that $X$ has at least $b$ requests outstanding at some time in
$[0,t]$ is at most $p+rt+\rhoh^{\,b}+\lambda E[T](1-\rhoh)\rhoh^{\,b-1}t$;
\item if $X$ and $Y$ start from $\pi$ conditioned on an event $G$ of the initial state with $\pi(G)>0$, the bounds
of (a) and (b) hold with their whole right sides divided by $\pi(G)$: $(p+rt)/\pi(G)$ in (a), and
$\big(p+rt+\rhoh^{\,b}+\lambda E[T](1-\rhoh)\rhoh^{\,b-1}t\big)/\pi(G)$ in (b).
\end{enumerate}
\end{corollary}
\begin{proof}
(a) Lemma~\ref{SH:lem-id} and Theorem~\ref{SH:thm-keep}; a request waits only after a blocked send
(App.~\ref{OV:sec}). (b) Before $\tau_1$ the requests outstanding in $X$ are those at the server of $Y$, $J(t)$ in
number. $J$ moves up by one at each send, so it reaches $b$ in $(0,t]$ only at a send that finds $J=b-1$; by
Lemma~\ref{D:LT-Lem43} (types (i) and (iii), $\psi=\mathbf 1\{J=b-1\}$) the expected number of such sends is
$t\lambda E[T]\,\pi(J=b-1)$, and $\pi(J\ge b)=\rhoh^{\,b}$. (c) Each bound of (a) and (b) is a sum of the
probabilities of events of the initial state ((E0) in keep mode, and $\{J(0)\ge b\}$), of the
expected numbers of the events (E1) in keep mode, and of the expected numbers of
sends counted in the proofs (the crossings of the theorem and the sends that find $J=b-1$). These indicators and
counts are non-negative, so their expectations given $G$ are at most $1/\pi(G)$ times those under $\pi$ (under
$\hat\pi$ in keep mode, $G$ being an event of the state at time~0), and so is their sum.
\end{proof}

%% file: sections/lean/appBurst.tex
\providecommand{\supp}[1]{\ref*{S-#1}}
\providecommand{\psref}[1]{\ifcsname r@#1\endcsname\ref{#1}\else\ref{#1}\fi}

\subsection{After a burst: the trap with probability at least an explicit bound}\label{BU:sec}

This sub-section bounds a time after a burst. We prove, for the
calibrated model at \num{GBPOOL300} tokens in keep mode, (a) a pathwise form of the miss certificate with the actual context
sizes, for every server of Definition~\ref{A:modelK}; and (b) that a burst of $B$ sessions with turn counts of the
law of $T$ keeps the hypothesis of (a) for ever with probability at least an explicit bound, for every server of total
rate at most one that is blind to the turn counts and has at most $\kappa_s$ of the requests sent from the start of
the burst on partly served at a time. On that event the path is trapped from the end of the burst window, or from the
end of the last tool call in progress at time~$0$ if that is later. The long proofs are in
App.~\ref{BU:S-sec}. App.~\ref{BU:W-sec} adds, for the servers with $\kappa_s=1$, a second bound for a burst
spread over a window, larger at the tests' burst (Theorem~\ref{BU:W-thm}). Every statement is about \modelK; none is about an engine.

\paragraph{Setting.} We assume (T1), (T2), (T3), (T5) and (T8) of App.~\ref{TM:sec-set} with the calibrated data of
App.~\ref{CN:numbers}: $e_k=x_k=\num{GBMODE1}+\num{GBMODG}(k-1)$ tokens for $k\le K=\num{GBMODK}$; $c^m_k=a'+b\,x_k$ with $a'=a-\num{BUAPSHIFT}\,b>0$, so
$c^m_k$ increases in $k$; $c^h_1=c^m_1$ and $c^h_k=c_{\min}$ for $k\ge2$; $q=\num{BUQ}$; $\bar z=5$\,s; keep mode;
$\poolM=\num{GBPOOL300}$; $\lambda=r\lmiss$ with $r>0$ ($\lmiss=\lref$ here); we put $c^m_0=0$. Fix $t_b\ge0$ and $w\ge0$,
and put $t_0=t_b+w$; the $B$ burst sessions, at deterministic times in $[t_b,t_0]$, are the only burst sessions. The
\emph{tracked} sessions are the burst sessions and the fresh sessions with epoch $>t_b$. Let $t_n$ be the time of the
$n$-th event, $X_n$ the event state after it (so $X(t)=X_n$ for the largest $n$ with $t_n\le t$), and
$n_0=\max\{n:t_n\le t_0\}$, so $X(t_0)=X_{n_0}$. For an event state $X_n$, $\Phi(X_n)$ is the sum of $x_{k(q)}$ over
the outstanding requests $q$ of tracked sessions in $X_n$ ($k(q)$ the turn index): a sum of context sizes, not the
occupancy of the pool. Put
\[n_\zeta=\min\{n\ge n_0:\Phi(X_n)\le\poolM-x_1\},\]
$\zeta=\max(t_{n_\zeta},t_0)$, with $\min\emptyset=\infty$; $\poolM-x_1=\num{BULEVEL}$ tokens. $\mathcal C_0$, $\sigma_0$
and $T_{\rm trap}$ are those of App.~\ref{A:sec-model} and App.~\ref{TM:sec-set}.

\paragraph{The servers.} Besides (C), (R) and (T7) we use two hypotheses.
(T9$^+$) \emph{Blindness for the tracked sessions:} (T9), asked also for the fresh sessions that arrive after $t_b$,
and read as a property of the server's rule on every history (item~\ref{A:modelK-con} defines the rule on every
history, realized or not). (P$_\kappa$) \emph{At most $\kappa_s$ partly served:} on every path, at every time, at most
$\kappa_s$ of the requests sent at or after $t_b$, the requests of the initial state not counted, have received
positive service and are not completed. This bounds the requests partly served, not those served at an instant. Both
hypotheses depend on the setting ($t_b$, the burst and the initial state). $\mathfrak S(\kappa_s)$ is the class of
servers that obey (C), (R), (T7), (T9$^+$) and (P$_\kappa$).

\begin{proposition}[Members of the class]\label{BU:prop-class}
(i) Every server of Definition~\ref{A:modelK} at this pool obeys (P$_\kappa$) with $\kappa_s=\num{SRL300}$; so
$\mathfrak S(\num{SRL300})$ contains every server that obeys (C), (R), (T7) and (T9$^+$), for instance unit-rate
processor sharing and unit-rate round robin among the running requests (the rate passes between them by turns; no
request leaves the running set before it completes, so this is not a preemption in the sense of App.~\ref{PE:sec}),
both with greedy FCFS admission.
(ii) The \emph{serial server}, the unit-rate server that gives rate $1$ to the running request admitted first, with
greedy FCFS admission (or any admission rule that does not read turn counts), is in $\mathfrak S(1)$: it serves the
admitted requests one at a time, each to completion, in the order of admission.
(iii) Let $\num{SRL300}$ or more burst sessions arrive at one instant into a system in which no request runs or waits.
Under unit-rate processor sharing, and under unit-rate round robin with a quantum below $c^m_1$, both with greedy FCFS
admission, almost surely $\num{SRL300}$ requests sent at that instant are partly served just after it (after
$\num{SRL300}$ quanta under round robin). So for such a burst neither server is in a class $\mathfrak S(\kappa_s)$ with
$\kappa_s<\num{SRL300}$.
\end{proposition}
\begin{proof}
(i) By (C) a request is served only while it runs, and it runs until it completes (the endogenous events are
admissions and completions, item~\ref{A:modelK-con}); so a partly served request runs, and by (Inv) and (H1) at most
$\lfloor\poolM/e_{\min}\rfloor=\num{SRL300}$ requests run. Processor sharing and round robin obey (C), (R) and (T7);
their rates and admissions read only the events, the running set, the admission order and the reservations, never a
turn count, as for (T9) in App.~\ref{TM:sec-set}, so they obey (T9$^+$). (ii) (C), (R), (T7) are immediate. A request
not of the initial state is served only once every request admitted before it has completed, and then until it
completes: at most one such request is partly served. In keep mode its rates, admissions, hit decisions and evictions
read only the events and the reservations $x_k$, never a turn count, on every history. (iii) Almost surely no other
request is sent at that instant (the fresh epochs and the tool times have densities). With greedy FCFS admission
$\num{SRL300}$ first turns are admitted at that instant, idle items being evicted on demand
($\num{SRL300}\cdot\num{GBMODE1}\le\poolM<\num{RTNCHEAD}\cdot\num{GBMODE1}$), and just after it (after $\num{SRL300}$ quanta under round robin)
all have positive service and none has completed, since each has work $c^m_1$.
\end{proof}

So (P$_\kappa$) with $\kappa_s=1$ is not the property of serving one request at each instant: round robin with greedy
FCFS admission and a quantum below $c^m_1$ has that property, and under the burst of (iii) it has $\num{SRL300}$
requests partly served. A server that keeps at most one request running and obeys (C), (R), (T7) and (T9$^+$) is in
$\mathfrak S(1)$, since a partly served request runs.

\paragraph{The potential.} For $\theta>0$ let $F_\theta(y)=-\theta^{-1}\log(1-q+q\,e^{-\theta y})$, $y\ge0$. For
$\theta,\kappa>0$, a vector $\psi=(\psi_1,\dots,\psi_{K+1})$ is \emph{admissible} if $\psi_{K+1}=0$ and, for $k\le K$,
\begin{equation}\label{BU:eq-adm}
0<\psi_k\le x_k,\qquad\psi_k\le\kappa\,c^m_k+F_\theta(\psi_{k+1}).
\end{equation}
The backward recursion $\psi_k=\min\{x_k,\kappa c^m_k+F_\theta(\psi_{k+1})\}$ gives one; it is the one used for the
numbers. Put $\bar\chi=\theta^{-1}\log(q+(1-q)e^{\theta\psi_1})$, $\chi_{\rm post}=(\bar\chi-\kappa c_{\min})^+$,
$\lambda_\theta=\lambda(1-e^{-\theta\psi_1})/\theta$, $\gamma=\lambda_\theta-\kappa$,
$k_1=\max\{k\in\{0,\dots,\num{BUK1MAX}\}:\psi_i\ge\psi_1\text{ for }2\le i\le k+1\}$ ($k=0$ always qualifies),
$P_s=\min\{w,\kappa_sc^m_{k_1},\kappa_sa'+b\poolM\}$ and
\[\Lambda_0=\psi_1B+\lambda_\theta w-\max\Big\{\frac{\bar\chi w}{c_{\min}},\frac{(\bar\chi+\chi_{\rm post})w}{c^m_1}
\Big\}-\kappa P_s.\]
For $\vartheta,h>0$ let $\psi_{\max}=\max_k\psi_k$, $\mathbf 1_w=\mathbf 1\{w>0\}$, $d_k=e^{\vartheta\psi_{k+1}}-1$,
\begin{gather*}
\rho_*=\max\{\max_{1\le k<K}d_k/c^m_k,\ \mathbf 1_wd_0/c_{\min}\},\\
\nu_*=\max\{\max_{1\le k<K}d_k/x_k,\ \mathbf 1_wd_0/x_1\},
\end{gather*}
$\beta_s=\min\{\kappa_s(e^{\vartheta\psi_{\max}}-1),\poolM\nu_*\}$ and $C_\Xi=\rho_*(\bar z+h)+\beta_s$.

\begin{theorem}[The trap after a burst, with a lower bound on its probability]\label{BU:thm}
Assume the setting above and any finite deterministic initial state.
\begin{enumerate}[label=(\alph*),leftmargin=*,itemsep=1pt]
\item \emph{(Pathwise; every server of Definition~\ref{A:modelK}.)} Every follow-up that ends a tool call
$c\notin\mathcal C_0$ and is sent at an event of index in $(n_0,n_\zeta]$ misses. Hence on $\{\zeta=\infty\}$: every
follow-up sent after $t_0$ that does not end a tool call in progress at time $0$ misses; $T_{\rm trap}\le\max(t_0,
\sigma_0)$; and in every event state $X_n$ with $n\ge n_0$, in particular in $X(t)$ for every $t\ge t_0$, the contexts
of the outstanding requests of the tracked sessions sum to more than $\poolM-x_1$, so at least $8$ requests are
outstanding (nothing more is implied about their number).
\item Assume a server of $\mathfrak S(\kappa_s)$. Let $\theta,\kappa>0$, $\psi$ admissible, $\vartheta,h,y>0$ with
$\gamma>0$, and $m_0=\Lambda_0-y-(\poolM-x_1)$. Then $P(\zeta<\infty)\le\varepsilon:=e^{-\theta y}+\varepsilon_T+
\varepsilon_d$, with
\[\varepsilon_T=\frac{e^{C_\Xi-\vartheta m_0}}{1-e^{-\vartheta\gamma h}},\]
$\varepsilon_d=(B+\lambda w)\,P(\mathrm{Poisson}(w/\bar z)\ge k_1-1)$ for $w>0$ and $\varepsilon_d=0$ for $w=0$. The
bound is below one only if $m_0>0$.
\end{enumerate}
The bound does not depend on the initial state, on $t_b$, or on where in $[t_b,t_0]$ the burst sessions arrive.
\end{theorem}

\begin{proof}[Proof of (a)]
The calibrated sizes obey (H1), (H2), so Lemma~\ref{A:ST-A2b}, which allows any lower bounds $\underline x_q\le x_q$
known at the send, applies with $\underline x_q=x_q=x_{k(q)}$ in keep mode, for any server. Let the event
$n\in(n_0,n_\zeta]$ be the send of $Q=(i,k+1)$ that ends $(i,k)\notin\mathcal C_0$. The state just before the send is
$X_{n-1}$ with $n-1\in[n_0,n_\zeta)$, so $\Phi(X_{n-1})>\poolM-x_1$. Session $i$ is in a tool call in $X_{n-1}$, so
every outstanding tracked request there belongs to another session, and
$\sum_{q}\underline x_q+s_i\ge\Phi(X_{n-1})+x_1>\poolM$ ($s_i=x_k\ge x_1$): $Q$ misses. On $\{\zeta=\infty\}$ every
send at a time $>t_0$ has index $>n_0$, so a follow-up that hits is sent by $t_0$ or ends a tool call of
$\mathcal C_0$, hence is sent by $\max(t_0,\sigma_0)$. $\Phi(X_n)>\poolM-x_1$ for $n\ge n_0$ by the definition of
$n_\zeta$; and $7\cdot\num{GBMODEMAX}<\num{BULEVEL}$ gives the $8$ requests.
\end{proof}

\paragraph{Proof of (b): the steps.} Fix the parameters. We list the steps; the new ones are proved here, the
others in App.~\ref{BU:S-sec}.

\emph{Coins.} Realize the turn counts of the tracked sessions by coins: $T_j=\min(\{k<K:\xi_{j,k}=1\}\cup\{K\})$ with
i.i.d.\ Bernoulli$(1-q)$ coins, independent of the other data $\mathcal D$ (the fresh sessions up to $t_b$ keep
i.i.d.\ turn counts in $\mathcal D$; the law of the model is unchanged). List the tracked completions in event order,
the $l$-th being $(j_l,k_l)$ at the event $n_l$ and time $\tau_l$; put $\xi_l=\xi_{j_l,k_l}$ if it exists and $k_l<K$,
and an independent coin $\eta_l$ otherwise; $\mathcal G_l=\sigma(\mathcal D,\xi_1,\dots,\xi_l)$.

\begin{lemma}[Fresh coins for every tracked session]\label{BU:lem-coins}
Under (T9$^+$), for every $l\ge1$: $n_l$, $\tau_l$, $(j_l,k_l)$ and the first $n_l$ events are
$\mathcal G_{l-1}$-measurable, and $P(\xi_l=1\mid\mathcal G_{l-1})=1-q$ almost surely.
\end{lemma}
\noindent The proof is in App.~\ref{BU:S-coins}.

\emph{Values.} A tracked session is \emph{early} in $X_n$ if it has completed a turn at a time $\le t_0$ and sent
nothing after $t_0$, and \emph{late} otherwise; its value is $\psi_1$ if early and $\psi_k$ if late, $k$ the turn index
of its outstanding or next request. $\Psi(X_n)$ sums the values of the tracked sessions present, $\Theta(X_n)$ those in
a tool call. As $\psi_k\le x_k$ and $\psi_1\le x_1$, $\Phi\ge\Psi-\Theta$ (V1). A completion is early if
$\tau_l\le t_0$ or its request was sent by $t_0$ and $k_l\ge2$; a \emph{switch} is the first send after $t_0$ of an
early session. $\Psi$ then changes by $-\psi_1$ at an early completion that ends its session, by
$(1-\delta_l)\psi_{k_l+1}-\psi_{k_l}$ at a late one ($\delta_l=1$ if the session ends), by $\psi_k-\psi_1$ at a switch
to turn $k$, by $\psi_1$ at an arrival, and not otherwise (V2) (App.~\ref{BU:S-val}).

\emph{Depth and accounting.} For $w>0$ let $G_d$ be the event that for no burst session and no fresh session with
epoch in $(t_b,t_0]$ the first $\max(k_1-1,0)$ tool times sum to at most $w$ (an empty sum is $0$); for $w=0$, $G_d$
is the whole space. Markov's inequality and (T2) give $P(G_d^c)\le\varepsilon_d$. On $G_d$, if $w>0$, early
completions have $k_l\le k_1<K$ and every switch is to a turn $k\le k_1+1$, so $\psi_k\ge\psi_1$. If $w=0$ there is no
early completion and no switch at all: each tracked request is sent at or after $t_b=t_0$ and has positive work,
served at rate at most one ((C), (T7)). With (C), (T7) and (P$_\kappa$), on $G_d$, the early completions and the late
work satisfy, for $n_0\le n\le n_\zeta$, $\bar\chi N^{\rm e}_n+\kappa S_n\le\Lambda'+\kappa(t_n-t_0)^+$, where
$N^{\rm e}_n$ counts the early completions and $S_n$ sums $c^m_{k_l}$ over the late ones among the first $n$ events,
and $\Lambda'=\psi_1B+\lambda_\theta w-\Lambda_0$ (App.~\ref{BU:S-acc}; a late completion is that of a turn~1
or of a follow-up that misses by (a), so its work is $c^m_{k_l}$).

\emph{The supermartingale.} Let $f_l=e^{\theta\psi_1\xi_l-\theta\bar\chi}$ for an early completion with $k_l<K$,
$f_l=e^{\theta\psi_{k_l}-\theta(1-\delta_l)\psi_{k_l+1}-\theta\kappa c^m_{k_l}}$ for a late one, $f_l=1$ otherwise. By
Lemma~\ref{BU:lem-coins} and \eqref{BU:eq-adm}, $E[f_l\mid\mathcal G_{l-1}]\le1$. With
$\mathsf A_t=e^{-\theta\psi_1N(t_b,t]+\theta\lambda_\theta(t-t_b)}$, a martingale in the arrivals, the product
$\Upsilon=\mathsf A_\rho\prod_{i\le l}f_i$, taken along the tracked completion epochs with $t_0$ inserted, has
$P(\sup\Upsilon\ge e^{\theta y})\le e^{-\theta y}$ (App.~\ref{BU:S-ville}: the coin step and the arrival
step are two expectation inequalities that chain; optional sampling at bounded stopping times needs no usual
conditions). On $G_Z=\{\sup\Upsilon<e^{\theta y}\}\cap G_d$, at $n=n_0$ and at every tracked completion $n=n_l$ after
$t_0$ with $n\le n_\zeta$, (V2) and the accounting give
\begin{equation}\label{BU:eq-low}
\Psi(X_n)>\Lambda_0+\gamma\,(\max(t_n,t_0)-t_0)-y,
\end{equation}
since almost surely no epoch is a completion time (App.~\ref{BU:S-null}), so the tracked arrivals by $t_n$
number $B+N(t_b,\max(t_n,t_0)]$.

\emph{Sessions in tool calls.} A tracked tool call $c=(j,k)$ starts at the completion of $(j,k)$ (event $n_c$, time
$L_c$) and ends at $\Gamma_c=L_c+Z_c$; its weight $g_c$ is $\psi_1$ if that completion is early and $\psi_{k+1}$ if
late, the value of $j$ during $c$. For $t_0\le u\le u'$ let $\Xi(u,u')$ be the sum of $g_c$ over the tracked tool
calls with $n_c\le n_\zeta$, $L_c\le u'$ and $\Gamma_c\ge u$.

\begin{lemma}[Weighted tool calls]\label{BU:lem-tool}
Under (C), (R), (T7) and (P$_\kappa$), $E[e^{\vartheta\,\Xi(u,u')}]\le e^{\rho_*(\bar z+u'-u)+\beta_s}$.
\end{lemma}
\begin{proof}
\emph{Step 1 (every locally finite path).} For $s<s'$ the sum of $\varphi_c=e^{\vartheta g_c}-1$ over the tracked
tool calls with $n_c\le n_\zeta$ and $L_c\in(s,s']$ is at most $\rho_*(s'-s)+\beta_s$. These start at distinct
tracked completions in $(s,s']$. The completed requests not partly served at $s$ received all their work in $(s,s']$,
at most $s'-s$ in all by (T7), and $\varphi_c$ is at most $\rho_*$ times the work: an early completion has work
$\ge c_{\min}$ and $\varphi_c=d_0$ (early completions exist only if $w>0$); a late one of turn $k$ before $n_\zeta$ is
a turn~1 or a follow-up that misses by (a), of work $c^m_k$, and $\varphi_c=d_k$. The tracked requests partly served
at $s$ (none is of the initial state) are at most $\kappa_s$ by (P$_\kappa$), each with
$\varphi_c\le e^{\vartheta\psi_{\max}}-1$; they run at $s$, so their contexts sum to at most $\poolM$ by (Inv), and
$\varphi_c\le\nu_*x_k$: their sum is at most $\poolM\nu_*$.
\emph{Steps 2 and 3} are those of the proof of Lemma~\ref{TT:lemT}, with the weights $g_c$: the product
$D_n=\prod_{m\le n}e^{\vartheta g_mI_m}/(1+\varphi_mp_m)$ has $E[D_n]=1$, because $g_m$ and
$\mathbf 1\{m\le n_\zeta\}$ are functions of the first $m$ events and, as in ($\alpha$), ($\beta$) there
(Lemmas~\ref{A:T1-LemG}, \ref{A:FM-LemS}, \ref{A:T1-PathMeas}), $Z_c$ is independent of the rest with law
$\mathrm{Exp}(\bar z)$; and Step~1 integrated against that law bounds $\sum\varphi_mp_m$ by $\rho_*(\bar z+u'-u)+
\beta_s$ (App.~\ref{BU:S-tool}).
\end{proof}

\begin{proof}[Proof of (b)]
Let $u_i=t_0+ih$, $\Xi_i=\Xi(u_i,u_i+h)$, $m_i=m_0+\gamma ih$ and $G_T=\{\Xi_i\le m_i\ \forall i\}$. By Markov's
inequality (valid for every real $m_i$) and Lemma~\ref{BU:lem-tool}, $P(G_T^c)\le\sum_ie^{C_\Xi-\vartheta m_0-
\vartheta\gamma hi}=\varepsilon_T$, so $P((G_Z\cap G_T)^c)\le\varepsilon$. Suppose $\zeta<\infty$ on $G_Z\cap G_T$
(off a null set) and let $n=n_\zeta$. Either $n=n_0$, or $n>n_0$ and the $n$-th event lowered $\Phi$ at a time $>t_0$,
which only a tracked completion does; in both cases \eqref{BU:eq-low} holds with $s=\zeta-t_0$ in place of
$\max(t_n,t_0)-t_0$. Let $i=\lfloor s/h\rfloor$. A tracked session in a tool call
$c$ in $X_n$ has $n_c\le n$, $L_c\le\zeta\le u_i+h$ and $\Gamma_c\ge\zeta\ge u_i$, and its value is $g_c$; so
$\Theta(X_n)\le\Xi_i\le m_0+\gamma s$, using $\gamma>0$. By (V1), $\Phi(X_n)\ge\Psi(X_n)-\Theta(X_n)>\Lambda_0-y-m_0=
\poolM-x_1$, against the definition of $n_\zeta$. If $m_0\le0$, $\varepsilon_T\ge e^{C_\Xi}\ge1$.
\end{proof}

\paragraph{Numbers.} Table~\ref{BU:tab} gives $1-\varepsilon$ in the calibrated model, optimised over
$(\theta,\vartheta,h,y)$ on a grid (two sizes, $\num{BUNK142W0R165T99}$ and $\num{BUNK142W60R165T99}$, from a finer search; App.~\ref{BU:S-num}), with
$\kappa$ just above the least value that gives $\psi_1=x_1$ and $\psi$ built by the recursion at that $\kappa$; every
printed value was evaluated again at its parameters in \num{BUDIG60}- and \num{BUDIG90}-digit decimal arithmetic from exact fractions, and
is rounded down (App.~\ref{BU:S-num}). At every entry $k_1\in\{\num{BUK1LO},\num{BUK1MID},\num{BUK1HI}\}$.
Its rows take two server classes. $\kappa_s=1$: a server that, of the requests sent from $t_b$ on (the requests of the
initial state not counted), has at most one partly served at any time (for example the serial server of
Proposition~\ref{BU:prop-class}(ii), which serves the admitted requests one at a time, each to completion, in the order
of admission). $\kappa_s=\num{SRL300}$: every server of the model that obeys (C), (R), (T7) and (T9$^+$)
(Proposition~\ref{BU:prop-class}; processor sharing among them).

\begin{table*}[t]\centering\small
\caption{Theorem~\ref{BU:thm}(b) in the calibrated model (\num{GBPOOL300} tokens, keep mode): lower bounds on
$P(\zeta=\infty)$, rounded down, for the two server classes $\kappa_s$ defined above and bursts at one instant ($w=0$)
or within $w=\num{BUW60}$\,s; last columns: the smallest $B$ found with $1-\varepsilon\ge\num{BUTGT90}$ and
$\ge\num{BUTGT99}$ (sufficient sizes, not thresholds of the theorem or of the model). A dash: no grid point gives
$\varepsilon<1$.}\label{BU:tab}
\begin{tabular}{@{}rrr|rrrrrrr|rr@{}}\toprule
$\kappa_s$&$w$ (s)&$r$&$B=\num{BUB200}$&\num{BUB225}&\num{BUB250}&\num{BUB300}&\num{BUB400}&\num{BUB450}&\num{BUB500}&$\num{BUTGT90}$&$\num{BUTGT99}$\\\midrule
1&0&\num{BURATE135}&\num{BUPK1W0R135B200}&\num{BUPK1W0R135B225}&\num{BUPK1W0R135B250}&\num{BUPK1W0R135B300}&\num{BUPK1W0R135B400}&\num{BUPK1W0R135B450}&\num{BUPK1W0R135B500}&\num{BUNK1W0R135T90}&\num{BUNK1W0R135T99}\\
1&0&\num{BURATE165}&\num{BUPK1W0R165B200}&\num{BUPK1W0R165B225}&\num{BUPK1W0R165B250}&\num{BUPK1W0R165B300}&\num{BUPK1W0R165B400}&\num{BUPK1W0R165B450}&\num{BUPK1W0R165B500}&\num{BUNK1W0R165T90}&\num{BUNK1W0R165T99}\\
1&\num{BUW60}&\num{BURATE135}&\num{BUPK1W60R135B200}&\num{BUPK1W60R135B225}&\num{BUPK1W60R135B250}&\num{BUPK1W60R135B300}&\num{BUPK1W60R135B400}&\num{BUPK1W60R135B450}&\num{BUPK1W60R135B500}&\num{BUNK1W60R135T90}&\num{BUNK1W60R135T99}\\
1&\num{BUW60}&\num{BURATE165}&\num{BUPK1W60R165B200}&\num{BUPK1W60R165B225}&\num{BUPK1W60R165B250}&\num{BUPK1W60R165B300}&\num{BUPK1W60R165B400}&\num{BUPK1W60R165B450}&\num{BUPK1W60R165B500}&\num{BUNK1W60R165T90}&\num{BUNK1W60R165T99}\\
\num{SRL300}&0&\num{BURATE135}&--&--&--&--&\num{BUPK142W0R135B400}&\num{BUPK142W0R135B450}&\num{BUPK142W0R135B500}&\num{BUNK142W0R135T90}&\num{BUNK142W0R135T99}\\
\num{SRL300}&0&\num{BURATE165}&--&--&--&--&\num{BUPK142W0R165B400}&\num{BUPK142W0R165B450}&\num{BUPK142W0R165B500}&\num{BUNK142W0R165T90}&\num{BUNK142W0R165T99}\\
\num{SRL300}&\num{BUW60}&\num{BURATE135}&--&--&--&--&\num{BUPK142W60R135B400}&\num{BUPK142W60R135B450}&\num{BUPK142W60R135B500}&\num{BUNK142W60R135T90}&\num{BUNK142W60R135T99}\\
\num{SRL300}&\num{BUW60}&\num{BURATE165}&--&--&--&--&\num{BUPK142W60R165B400}&\num{BUPK142W60R165B450}&\num{BUPK142W60R165B500}&\num{BUNK142W60R165T90}&\num{BUNK142W60R165T99}\\\bottomrule
\end{tabular}
\end{table*}

So at $\num{BURATE135}\,\lref$, for a server of $\mathfrak S(1)$ and a burst of $\num{BUB200}$ sessions arriving at
one instant, $P(\zeta=\infty)\ge\num{BUPK1W0R135B200D3}$ ($\num{BUPK1W0R165B200D3}$ at $\num{BURATE165}\,\lref$); for a
burst spread anyhow over a minute the bound reaches $\num{BUTGT90}$ at $\num{BUNK1W60R135T90}$ and
$\num{BUNK1W60R165T90}$ sessions ($\num{BURATE135}$ and $\num{BURATE165}\,\lref$).
For every blind server of total rate at most one, processor sharing included, it reaches $\num{BUTGT90}$ at
$\num{BUNK142W0R135T90}$ and $\num{BUNK142W0R165T90}$ sessions arriving together and at $\num{BUNK142W60R135T90}$ and
$\num{BUNK142W60R165T90}$ within a minute.
Theorem~\ref{BU:thm} gives little for the tests' burst, \num{TMCASCB} sessions within \num{TMCASCW}: for
$\mathfrak S(1)$ its bound is $\num{BUPK1W60R135B200D3}$ and $\num{BUPK1W60R165B200D2}$ ($\num{BURATE135}$ and
$\num{BURATE165}\,\lref$), and for $\mathfrak S(\num{SRL300})$ the search finds no bound below one.
Theorem~\ref{BU:W-thm} gives larger bounds for the servers of $\mathfrak S(1)$, the largest for those that serve the
tracked requests in the order of sending (App.~\ref{BU:W-sec}); for $\mathfrak S(\num{SRL300})$, processor sharing
among it, nothing more is proved, and Conjecture~\ref{TM:persist} stays open.

\begin{remark}[What Theorem~\ref{BU:thm} does not cover]\label{BU:rem-not}
Part (b) uses (T9$^+$) in Lemma~\ref{BU:lem-coins}; servers whose rules read the turn counts, which (R) allows, are not
covered (part (a) holds for them), and whether (b) can fail for them is not proved. Servers that preempt
(App.~\ref{PE:sec}) are not servers of Definition~\ref{A:modelK}; neither part covers them. Not covered either: bursts
of given turn counts, other tool laws, free mode, other pools, and the form conditional on the state at a random time;
the theorem does cover the state the model itself reaches at $t_b$, since $t_b$ is arbitrary.
The proof here values a session by an exponential form of its
expected remaining work instead of its largest work, sums the actual contexts in the miss certificate instead of
counting each at the smallest, and bounds arrivals and session ends by one exponential supermartingale.
\end{remark}

\subsubsection{A burst spread over a window, for the servers of \texorpdfstring{$\mathfrak S(1)$}{S(1)}}\label{BU:W-sec}
Theorem~\ref{BU:thm} gives little for the tests' burst of \num{TMCASCB} sessions
within \num{TMCASCW} (Table~\ref{BU:tab}). For the servers of $\mathfrak S(1)$ a second proof prices the window by a
value function of the time left in it and charges the tool calls that end after it (Theorem~\ref{BU:W-thm}). The proofs
are in App.~\ref{BU:S-W-sec}. Every statement is about \modelK; none is about an engine.

\paragraph{Setting.} That of App.~\ref{BU:sec}: (T1), (T2), (T3), (T5) and (T8) with the calibrated data, keep mode,
$\poolM=\num{GBPOOL300}$, $\lambda=r\lmiss$, any finite deterministic initial state, and $B$ burst sessions at
deterministic times in $[t_b,t_0]$, $t_0=t_b+w$, $w\ge0$, with turn counts i.i.d.\ of the law of $T$ and independent of
the other data (T8). The tracked sessions, $n_0$, $X_n$, $\Phi$, $n_\zeta$, $\zeta$ and $\mathcal C_0$ are those of
App.~\ref{BU:sec}; $\prec$ is the order of the sends (App.~\ref{A:sec-model}).

\paragraph{Two classes of servers.} $\mathfrak S(1)$ is the class $\mathfrak S(\kappa_s)$ of App.~\ref{BU:sec} with
$\kappa_s=1$: the servers that obey (C), (R) and, on every path,
\begin{itemize}[leftmargin=*,itemsep=1pt]
\item[(T7)] the total rate is at most one;
\item[(P$_\kappa$)] with $\kappa_s=1$: at every time at most one of the requests sent at or after $t_b$ (the requests of
the initial state not counted) has received positive service and is not completed;
\item[(T9$^+$)] the rule, on every history, does not change when the turn count $T_j$ of a burst session or of a fresh
session that arrived after $t_b$ is replaced by any $T'_j$ with $\min(T'_j,c_j+1)=\min(T_j,c_j+1)$, $c_j$ the number of
turns of $j$ completed so far.
\end{itemize}
$\mathfrak S_{\rm ord}(1)$ is the class of the servers of $\mathfrak S(1)$ that also obey
\begin{itemize}[leftmargin=*,itemsep=1pt]
\item[(Ord)] \emph{order of sending:} on every path, at every time, a request of a tracked session receives service at a
positive rate only if every request of a tracked session sent before it (earlier in $\prec$) has completed.
\end{itemize}
A server of $\mathfrak S(1)$ may choose the order of service, may idle, and may use any admission rule of the model that
does not read turn counts. A server of $\mathfrak S_{\rm ord}(1)$ has no choice of the order among the requests of the
tracked sessions; (Ord) says nothing about the requests of the other sessions.

\begin{proposition}[A member of $\mathfrak S_{\rm ord}(1)$]\label{BU:W-prop-member}
An example is the unit-rate server that takes the admitted requests one at a time, each to completion, in the order of
admission (the serial server of Proposition~\ref{BU:prop-class}(ii), with any admission rule that does not read turn
counts).
\end{proposition}
\begin{proof}
It is in $\mathfrak S(1)$ by Proposition~\ref{BU:prop-class}(ii). Admission is FCFS without skipping
(item~\ref{A:modelK-fcfs}), so a request sent earlier is admitted earlier. A request receives service only while it is
the running request admitted first; then every request admitted before it, so every request sent before it, has
completed.
\end{proof}
These servers are servers of the model; neither is the engines' server nor the server of the paper's calibrated
simulations, and processor sharing, and round robin with a quantum below $c^m_1$, both with greedy FCFS admission,
belong to neither class (Proposition~\ref{BU:prop-class}(iii), for a burst at one instant).

\paragraph{The constants.} Fix $\theta,\kappa>0$, an admissible $\psi$ \eqref{BU:eq-adm}, a premium $\mu\ge0$ and a cap
$\phi>0$; put $\phi_k=\min(\psi_k,\phi)$ for $2\le k\le K$, $\phi_{K+1}=0$, and
$P_k=\min\{\psi_k,\ \kappa c_{\min}+F_\theta(\phi_{k+1})\}$ for $2\le k\le K$. \emph{Window functions} on $[0,w]$:
$H_K\equiv0$; for $k=K-1,\dots,1$,
\begin{multline}\label{BU:W-eq-H}
e^{-\theta H_k(u)}=1-q+q\Big[e^{-u/\bar z-\theta\phi_{k+1}}\\
+\int_0^u\frac{e^{-z/\bar z}}{\bar z}\,e^{-\theta V_{k+1}(u-z)}\,dz\Big],
\end{multline}
and, for $2\le k\le K$ (the infimum over the empty set is $+\infty$),
\begin{equation}\label{BU:W-eq-V}
V_k(u)=\min\Big\{P_k,\ \kappa(1+\mu)c_{\min}+\inf_{0\le u'\le u-c_{\min}}H_k(u')\Big\};
\end{equation}
the \emph{window value} is
\begin{equation}\label{BU:W-eq-v1}
v_1=\min\Big\{\psi_1,\ \kappa(1+\mu)c^m_1+\inf_{0\le u'\le w-c^m_1}H_1(u')\Big\}.
\end{equation}
$V_k$ is non-increasing and bounded, so $H_k$ is well defined and continuous, the infima are attained, and
$0<V_k\le P_k\le\psi_k\le x_k$, $0<v_1\le\psi_1$. Put $\lambda_\theta=\lambda(1-e^{-\theta\psi_1})/\theta$,
$\lambda_v=\lambda(1-e^{-\theta v_1})/\theta$, $\gamma=\lambda_\theta-\kappa$,
\begin{gather*}
\Lambda_W=v_1B+\big(\lambda_v-\kappa(1+\mu)\big)w,\\
m_W=\Lambda_W-y-(\poolM-x_1).
\end{gather*}
\emph{The sojourn bound.} Let $\bar C_w=\lfloor w/c_{\min}\rfloor$, $m_P(0)=0$ and
$m_P(n)=\min\{x_Kn,\ x_1n+\num{GBMODG}\,\bar C_w\}$ for $n\ge1$. For $w>0$ let $W_1$ be the least of
\begin{gather*}
\min_{n\ge0}\big[c_{\min}n+b\,(\poolM-x_1-x_K-m_P(n))^+\big],\\
\min_{n\ge1}\big[c_{\min}(n-1)+b\,(\poolM-x_1-m_P(n))^+\big],
\end{gather*}
and $W_1=b\,(\poolM-x_1-x_K)$ for $w=0$ ($W_1\ge\num{BUWTWONE}$\,s at $w=\num{BUW60}$\,s and $W_1\ge\num{BUWTWONEI}$\,s
at $w=0$). \emph{Types.} The set $\mathcal T$ of types $\tau=(g_\tau,\sigma_\tau,\omega_\tau)$ holds the late types
$(\psi_{k+1},x_{k+1}-\psi_{k+1},c^m_k)$, $1\le k<K$, and, if $w>0$, the early types
$(\phi_{k+1},x_{k+1}-\psi_{k+1},c_{\min})$, $2\le k<K$. For $\vartheta>0$, $d\ge0$, $\tau\in\mathcal T$ let
$A_{\tau,d}(r)=e^{\vartheta g_\tau}-1$ for $r\le0$ and, for $r>0$,
\begin{multline}\label{BU:W-eq-A}
A_{\tau,d}(r)=\Big[(e^{\vartheta g_\tau}-1)e^{-r/\bar z}\\
-(1-e^{-\vartheta\sigma_\tau})\big(e^{-(r-d)^+/\bar z}-e^{-r/\bar z}\big)\Big]^+,
\end{multline}
and, for $h>0$,
\begin{equation}\label{BU:W-eq-C}
C^\circ(\vartheta,d)=\int_0^\infty\max_{\tau\in\mathcal T}\frac{A_{\tau,d}(s-h-\omega_\tau)}{\omega_\tau}\,ds .
\end{equation}

\begin{theorem}[A burst within a window, for the servers of $\mathfrak S(1)$ and $\mathfrak S_{\rm ord}(1)$]\label{BU:W-thm}
Assume the setting above: the calibrated model, keep mode, $\poolM=\num{GBPOOL300}$, any finite deterministic initial
state, the $B$ burst sessions at any deterministic times in $[t_b,t_0]$, $t_0=t_b+w$, $w\ge0$, and (T8). Let
$\theta,\kappa>0$, $\psi$ admissible, $\mu\ge0$, $\phi>0$, $y>0$, $0<h<W_1$ and $\vartheta_i>0$ for $i\ge0$, and assume
$\gamma>0$.
\begin{enumerate}[label=(\Alph*),leftmargin=*,itemsep=1pt]
\item For every server of $\mathfrak S(1)$,
\[P(\zeta<\infty)\le e^{-\theta y}+\sum_{i\ge0}e^{C^\circ(\vartheta_i,0)-\vartheta_i(m_W+\gamma ih)}.\]
\item For every server of $\mathfrak S_{\rm ord}(1)$, with $d_i=\min(W_1-h,ih)$,
\[P(\zeta<\infty)\le e^{-\theta y}+\sum_{i\ge0}e^{C^\circ(\vartheta_i,d_i)-\vartheta_i(m_W+\gamma ih)}.\]
\end{enumerate}
On $\{\zeta=\infty\}$ the conclusions of Theorem~\ref{BU:thm}(a) hold: every follow-up sent after $t_0$ that does not end
a tool call in progress at time~$0$ misses, and in $X(t)$ for every $t\ge t_0$ the contexts of the outstanding requests
of the tracked sessions sum to more than $\poolM-x_1=\num{BULEVEL}$ tokens. The bounds do not depend on the initial
state, on $t_b$ or on where in $[t_b,t_0]$ the burst sessions arrive.
\end{theorem}

\paragraph{Numbers.} Table~\ref{BU:W-tab} gives the bounds at $B=\num{BUB200}$ (App.~\ref{BU:S-W-num}). In
words, for the first row: in the calibrated model (keep mode, a pool of \num{GBPOOL300} tokens), let \num{BUB200}
sessions arrive at arbitrary times within one minute, on top of the Poisson arrivals of fresh sessions, their turn
counts drawn independently from the model's law. Take any server of total rate at most one that, among the requests
sent from the start of the burst on, has at most one partly served request at any time, serves these requests in the
order in which they were sent, and whose rule does not read the turn counts of the burst sessions and of the later
sessions. Then, from any finite initial state and for every placement of the \num{BUB200} arrivals within the minute,
with probability at least \num{BUWTPO135} at \num{BURATE135} times the reference rate and at least \num{BUWTPO165} at
\num{BURATE165} times, the contexts of the outstanding requests of these sessions sum to more than \num{BULEVEL} tokens
at every time after the minute, and every follow-up sent after the minute that does not end a tool call in progress at
time~$0$ misses. (Theorem~\ref{BU:W-thm}(B) with $w=\num{BUW60}$\,s: such a server of Definition~\ref{A:modelK} is in
$\mathfrak S_{\rm ord}(1)$, and these sessions are the tracked ones.) If the server may choose the order of service
(the other conditions unchanged), the same conclusion holds with probability at least \num{BUWTPA135} at
\num{BURATE135} times the reference rate and at least \num{BUWTPA165} at \num{BURATE165} times (part (A)). For the order
of sending and a one-minute window, the bound is at least \num{BUWTP202} with \num{BUWTB202} sessions and
\num{BUWTP205} with \num{BUWTB205} sessions at \num{BURATE135} times the reference rate, and at least \num{BUWTP198}
with \num{BUWTB198} sessions at \num{BURATE165} times; these are sufficient burst sizes for the bound, not thresholds.
The bounds were computed in double precision, with every grid bound rounded outward and relative safety factors, and
recomputed by a second program written without the first one's library (at $B=\num{BUB200}$: for part (A), and for
part (B) within a minute); they are printed with three decimals, rounded down. Unlike the entries of Table~\ref{BU:tab}, they were not
evaluated again in decimal arithmetic.

\begin{table}[t]\centering\small
\caption{Theorem~\ref{BU:W-thm} in the calibrated model (\num{GBPOOL300} tokens, keep mode), $B=\num{BUB200}$: lower
bounds on $P(\zeta=\infty)$, three decimals, rounded down, for the classes $\mathfrak S_{\rm ord}(1)$ (part (B)) and
$\mathfrak S(1)$ (part (A)) defined in App.~\ref{BU:W-sec}; servers of the model, not an engine.}\label{BU:W-tab}
\begin{tabular}{@{}llrr@{}}\toprule
Class, part&Burst&$\num{BURATE135}\,\lref$&$\num{BURATE165}\,\lref$\\\midrule
$\mathfrak S_{\rm ord}(1)$, (B)&within \num{BUW60}\,s&\num{BUWTPO135}&\num{BUWTPO165}\\
$\mathfrak S(1)$, (A)&within \num{BUW60}\,s&\num{BUWTPA135}&\num{BUWTPA165}\\
$\mathfrak S_{\rm ord}(1)$, (B)&at one instant&\num{BUWTPOI135}&\num{BUWTPOI165}\\
$\mathfrak S(1)$, (A)&at one instant&\num{BUWTPAI135}&\num{BUWTPAI165}\\\bottomrule
\end{tabular}
\end{table}

\begin{remark}[Random arrival times]\label{BU:W-rem-random}
The bounds hold for every placement of the arrivals within the minute, hence also for arrival times that are random and
independent of the other data of the model, such as uniform in the minute; nothing better is proved for the uniform law.
Precisely: let the burst times be random, with values in $[t_b,t_0]$, independent of the five families of (P5), and
let the server be in the class for every placement. \emph{Proof.} The path is a
measurable function of the burst times and of the other data (the proof of Lemma~\ref{A:T1-PathMeas}(a), in which the
next arrival is a measurable function of the burst times); by independence and Fubini's theorem $P(\zeta<\infty)$ is the
integral, over the law of the burst times, of the probability with those times fixed, which is at most the bound of
Theorem~\ref{BU:W-thm}, the same for every placement.
\end{remark}
Theorem~\ref{BU:W-thm} uses (T9$^+$), exponential tool times, keep mode and this pool: the exclusions of
Remark~\ref{BU:rem-not} apply to it too. For a server of
$\mathfrak S(1)$ that chooses the order of service only part (A) is proved.

%% file: sections/lean/unified_appE_ext.tex
\subsection{Sharper persistence bound: proved constants and simulation comparison}\label{SH:top}
App.~\ref{SH:sec} states and proves the lifetime bound that Sec.~\ref{sec5:time} states in words
(Theorem~\ref{SH:thm-keep}, Corollary~\ref{SH:cor}). This section gives what the paper does not print: the proof that the
constants of Table~\ref{SH:tab} are upper bounds, with every cut and rounding error bounded (Sec.~\ref{SH:sec-rig}),
and the proved bounds in the calibrated model (Sec.~\ref{SH:sec-num}). Its notation is that of the
paper's App.~\ref{SH:sec}.

\subsubsection{The constants are proved bounds}\label{SH:sec-rig}

The values of $p$ and $r$ of keep mode in Table~\ref{SH:tab} are proved upper bounds of the quantities of
Theorem~\ref{SH:thm-keep}, in the calibrated model
(\clause{LIFE2CAL}). This part gives the argument: the laws are exact on a lattice (Lemma~\ref{SH:lem-lat}), the two
cuts are bounded (Lemmas~\ref{SH:lem-cut} and~\ref{SH:lem-ch}), inputs are rounded up (Lemma~\ref{SH:lem-mono}), and
the rounding of the arithmetic is bounded (Lemmas~\ref{SH:lem-fp} and~\ref{SH:lem-dir}).

\paragraph{The model's constants.} $T=\min(\mathrm{Geom}(1/15),60)$, so $G_k=(14/15)^{k-1}$; $e_k=x_k=2100+650(k-1)$
tokens; $\bar z=5$\,s; the hit costs are $c_1=a+2000b$ and $c_k=a+551b$ for $k\ge2$, where $(a,b)$ solves the two
calibration equations $\sum_kG_k(a+bu^m_k)=W_m$ and $\sum_kG_k(a+bu^h_k)=W_h$, with $u^m_k=2000+650(k-1)$,
$u^h_1=2000$, $u^h_k=551$, $W_m=1/\lref$ and $W_h$ the calibrated all-hit work. We read $\lref$ and $W_h$ as the
binary64 numbers of the calibration, that is, as exact rationals, and solve the equations exactly; then $\lambda$
(a decimal multiple of $\lref$), $a_k:=\lambda G_kc_k$, $\rhoh=\sum_ka_k$, $\nu_k=\lambda\bar zG_{k+1}$ and
$\nu=\sum_k\nu_k$ are exact rationals. (The floating-point fit of the earlier evaluation agrees with this one to
about $10^{-16}$, relatively.)

\begin{lemma}[The laws are exact on the 50-token lattice; rests on the product form, proved in App.~\ref{PF:sec}]\label{SH:lem-lat}
Let $L=50$ tokens, $\varepsilon_k=e_k/L=42+13(k-1)$, and $m=\lfloor\poolM/L\rfloor$.
\begin{enumerate}[label=(\alph*), leftmargin=*, itemsep=1pt]
\item $A^0$, $C^0$, $W^0$, $W^0_+$ take values in $L\mathbb N$, and for integers $i\le j$ and every
$V\in L\mathbb N$: $V\le\poolM\iff V/L\le m$ and $\poolM-jL<V\le\poolM-iL\iff m-j<V/L\le m-i$.
\item The law $f_A$ of $A^0/L$ solves $f_A(0)=1-\rhoh$, $f_A(y)=\sum_ka_kf_A(y-\varepsilon_k)$ for $y\ge1$.
\item The law $g$ of $\sum_kI_kx_k/L$ solves $g(0)=e^{-\nu}$, $yg(y)=\sum_{k<K}\varepsilon_k\nu_kg(y-\varepsilon_k)$.
\item For $j\ge1$ put $q_j=\lambda\bar z/(j+\lambda\bar z)$ and let $h_j$ solve $h_j(0)=1-q_j$,
$h_j(y)=\sum_kq_jP(T=k)h_j(y-\varepsilon_k)$. Let $\kappa$ have $P(\kappa=k)=\nu_k/\nu$ and $t$ be the law of
$x_\kappa/L$. Then $W^0/L$ has the law
\[f_A*\sum\nolimits_{n\ge0}P(I=n)\,t^{*n}*h_1*\dots*h_n,\]
and $W^0_+/L$ the same with $h_1*\dots*h_{n+1}$.
\end{enumerate}
\end{lemma}
\begin{proof}
(a) Every $e_k$ and $x_k$ is a multiple of $L$. For an integer $n$, $n\le\poolM/L$ iff $n\le m$, and
$n>\poolM/L-j$ iff $n+j\ge m+1$. (b) Under $\pi$ (App.~\ref{D:LT-FactPF}) the number at the server is geometric,
$P(J=n)=(1-\rhoh)\rhoh^{\,n}$, with i.i.d.\ classes of law $a_k/\rhoh$; so $f_A=(1-\rhoh)\sum_na^{*n}$, which
solves $f_A=(1-\rhoh)\delta_0+a*f_A$. (c) The $I_k$ are independent Poisson($\nu_k$); the generating function
$\exp(\sum_k\nu_k(s^{\varepsilon_k}-1))$, differentiated, gives the recursion. (d) By
Lemma~\ref{SH:lem-aug}(iii), given $I=n$ the ages are i.i.d.\ $\mathrm{Exp}(\bar z)$, independent of the classes,
of $A^0$ and of the record. Their maximum is $D_1+\dots+D_n$ with independent $D_j\sim\mathrm{Exp}$ of mean $\bar z/j$
(the spacings of exponential order statistics). Cut $(0,\max_ia_i)$ into consecutive pieces of lengths $D_j$.
Given the lengths, the points of the record in the pieces are independent Poisson numbers of means $\lambda D_j$
with i.i.d.\ marks; integrating over $D_j$, the number in piece $j$ is geometric,
$\int_0^\infty e^{-\lambda d}\frac{(\lambda d)^i}{i!}\frac j{\bar z}e^{-jd/\bar z}\,dd=(1-q_j)q_j^{\,i}$, and the
pieces are independent. So $\Gamma(\max_ia_i)/L$ has the law $h_1*\dots*h_n$ ($h_j$ solves the recursion of (b)
for a geometric compound), independent of the items, which have the law $t^{*n}$. For $W^0_+$ the $n+1$ ages
include $Z$.
\end{proof}

\begin{lemma}[The two cuts]\label{SH:lem-cut}
Fix integers $X\ge m$ and $n^*$ with $n^*+2>\nu$. (a) The values on $\{0,\dots,X\}$ of every recursion and
convolution of Lemma~\ref{SH:lem-lat} use only values on $\{0,\dots,X\}$. (b) $P(I>n^*)\le P(I=n^*+1)/(1-\nu/(n^*+2))
=:R$. (c) Let $\tilde f_W$, $\tilde f_{W+}$ be the sums of Lemma~\ref{SH:lem-lat}(d) cut at $n\le n^*$, on
$\{0,\dots,X\}$. Then $p_{\mathsf W}\le\tilde f_W((m,X])+R+P(W^0/L>X)$ and, for $i\le j$, $P(m-j<W^0/L\le m-i)\le
\tilde f_W((m-j,m-i])+R$; the same holds for $W^0_+$, and for $A^0$, $C^0$ with $R=0$.
\end{lemma}
\begin{proof}
(a) All laws live on $\mathbb N$. (b) $P(I=n+1)/P(I=n)=\nu/(n+1)\le\nu/(n^*+2)$ for $n>n^*$: a geometric series.
(c) The neglected terms are non-negative and their total mass is $P(I>n^*)$.
\end{proof}

\begin{lemma}[Rounding the inputs up]\label{SH:lem-mono}
Every value on $\{0,\dots,X\}$ of $f_A$, $g$, $h_j$, $\tilde f_W$, $\tilde f_{W+}$ and $f_A*g$ is a polynomial with
non-negative coefficients in the inputs $1-\rhoh$, $a_k$, $e^{-\nu}$, $\varepsilon_k\nu_k$, $1-q_j$, $q_jP(T=k)$,
$\nu_k/\nu$ and $P(I=n)$, $n\le n^*$ (the division by $y$ in (c) of Lemma~\ref{SH:lem-lat} is by a fixed
integer). So no value decreases when every input is replaced by a larger number.
\end{lemma}
\begin{proof}
Induction on $y$ in each recursion; sums and convolutions of non-negative arrays are non-decreasing in each entry.
\end{proof}

\begin{lemma}[The tail beyond the arrays]\label{SH:lem-ch}
Let $\theta>0$, $S(\theta)=\sum_ka_ke^{\theta\varepsilon_k}<1$, $\phi_T(\theta)=\sum_kP(T=k)e^{\theta\varepsilon_k}$
and $q_1\phi_T(\theta)<1$. With $\gamma=(1-q_1)/(1-q_1\phi_T(\theta))$,
\begin{gather*}
P(A^0/L>X)\le\frac{1-\rhoh}{1-S(\theta)}\,e^{-\theta(X+1)},\\
P(C^0/L>X)\le\frac{1-\rhoh}{1-S(\theta)}\,e^{\sum_k\nu_k(e^{\theta\varepsilon_k}-1)-\theta(X+1)},\\
P(W^0/L>X)\le\frac{1-\rhoh}{1-S(\theta)}\,e^{\sum_k\nu_k(\gamma e^{\theta\varepsilon_k}-1)-\theta(X+1)}.
\end{gather*}
\end{lemma}
\begin{proof}
$V/L>X$ iff $V/L\ge X+1$; Markov's inequality for $e^{\theta V/L}$. $E[e^{\theta A^0/L}]=(1-\rhoh)/(1-S(\theta))$
by (b) of Lemma~\ref{SH:lem-lat}; $C^0$ adds independent Poisson numbers. For $W^0$: the generating function of
$h_j$ at $e^\theta$ is $(1-q_j)/(1-q_j\phi_T(\theta))$, which increases in $q_j$ because $\phi_T\ge1$, and
$q_j\le q_1$; so given $I=n$ the record adds at most $\gamma^n$, and
$\sum_nP(I=n)(\gamma\sum_k\tfrac{\nu_k}\nu e^{\theta\varepsilon_k})^n$ is the stated exponential.
\end{proof}

\begin{lemma}[Floating-point rounding; assumes IEEE 754 binary64 in the library]\label{SH:lem-fp}
Let $u=2^{-53}$ and $\ell=-\ln(1-u)$. Assume every operation of the evaluation is a binary64 operation rounded to
nearest (a fused multiply-add rounded once is allowed), and every convolution output is formed as a sum of the
products $\alpha_i\beta_{y-i}$ in some order (no transform). (a) If $\hat s$ is the computed value of
$\sum_{i\le n}\alpha_i\beta_i$, with $\alpha_i,\beta_i\ge0$ binary64 numbers and the additions in any order, and
$\hat s\ge2^{-1021}$, then $\sum_i\alpha_i\beta_i\le e^{2n\ell}\hat s$. (b) If $\hat r$ is the computed $\hat s/y$,
$y\ge1$ an integer, and $\hat r\ge2^{-1020}$, then $\hat s\ge2^{-1021}$ and $\hat s/y\le e^{2\ell}\hat r$. (c) Let
every stored value be formed from earlier stored values and binary64 inputs by (a) or (b), and assign it a rounding-step count
$\varepsilon$: $2n$ for a sum of $n$ products, $2$ for a division, plus the largest count among the
stored values it uses (for a product of two stored values, the sum of their counts). If every stored value
$\hat v$ is $0$ exactly where the exact value $v$ of the same recursion on the same inputs is $0$, and
$\hat v\ge2^{-1020}$ elsewhere, then $v\le e^{\varepsilon\ell}\hat v$ for every stored value.
\end{lemma}
\begin{proof}
For an exact non-negative result $z$, rounding to nearest gives $\mathrm{fl}(z)\ge(1-u)z=e^{-\ell}z$ when
$z\ge2^{-1022}$, $\mathrm{fl}(z)=z$ for a sum below $2^{-1022}$ (it is representable), and
$\mathrm{fl}(z)\ge z-\eta$, $\eta=2^{-1075}$, for a product or quotient below $2^{-1022}$. (a) Each computed
product is at least $e^{-\ell}\alpha_i\beta_i-\eta$, and each term passes through at most $n-1$ rounded additions,
each of which loses at most the factor $e^{-\ell}$; so $\hat s\ge e^{-n\ell}\sum_i\alpha_i\beta_i-n\eta$ (with a
fused operation the product is not rounded apart, which only helps). Since $\eta\le u\hat s$,
$\sum_i\alpha_i\beta_i\le e^{n\ell}(1+nu)\hat s\le e^{2n\ell}\hat s$. (b) $\hat r\ge e^{-\ell}\hat s/y-\eta$ and
$\eta\le u\hat r$ give the bound; $\hat s/y\ge(1-u)\hat r>2^{-1021}$. (c) Induction in the order of evaluation. If
$\hat v=0$ then $v=0$. Otherwise $v=\sum_ic_iw_i$ with $c_i$ inputs or stored values and $w_i$ stored values, and
$v\le\sum_ic_ie^{\varepsilon_i\ell}\hat w_i\le e^{(\max_i\varepsilon_i)\ell}\sum_ic_i\hat w_i$, to which (a) or
(b) applies.
\end{proof}
The script checks the hypothesis of (c) for every stored array: it computes, in integer arithmetic, the set where
the exact value is positive (all inputs used are positive), and compares. In every cell below the check passes,
the smallest stored positive value is above $10^{-189}$, far above $2^{-1020}$, and
$\varepsilon\ell\le1.9\times10^{-9}$.

\begin{lemma}[Directed evaluation of the inputs and of the final bounds]\label{SH:lem-dir}
(a) Each input of Lemma~\ref{SH:lem-mono} that is a rational is rounded to the least binary64 number not below
it, found by exact comparison. (b) $e^{-\nu}$ and $P(I=n)=e^{-\nu}\nu^n/n!$ are bounded above in decimal arithmetic
of 60 digits rounded toward $+\infty$, with $e^{-\nu}\le\exp(-\nu^-)$ for a lower decimal $\nu^-\le\nu$ and the
decimal exponential moved one unit up; this is an upper bound because that exponential is correctly rounded
(the documented behaviour of Python's \texttt{decimal} module, which we assume). (c) The sums over the windows and
tails are formed exactly, as rationals, from the stored binary64 values, multiplied by an upper bound of
$e^{\varepsilon\ell}$ (with $\ell\le u+u^2$), and combined with $R$ and the Chernoff bound of
Lemma~\ref{SH:lem-ch}, the latter evaluated at a decimal $\theta$ in the same directed arithmetic, with
$1-S(\theta)$ and $1-q_1\phi_T(\theta)$ bounded below and checked positive.
\end{lemma}
\begin{proof}
Each step rounds in the direction that keeps an upper bound (a lower bound for denominators), and every
operation is a sum, product or quotient of non-negative quantities, or an exponential.
\end{proof}

\begin{proposition}[The constants of Table~\ref{SH:tab} are proved; rests on the product form, proved in App.~\ref{PF:sec},
and on the arithmetic of Lemmas~\ref{SH:lem-fp} and~\ref{SH:lem-dir}]\label{SH:prop-num}
In the calibrated model, for each pool and rate of Table~\ref{SH:tab}, the
printed $p$ and $r$ of keep mode are at least $p_{\mathsf W},r_{\mathsf W}$; so the printed lower bounds on
$E[\tau_1]$ and upper bounds on $P(\tau_1\le t)$ of keep mode hold, by Theorem~\ref{SH:thm-keep}.
\end{proposition}
\begin{proof}
By Lemmas~\ref{SH:lem-lat} and~\ref{SH:lem-cut}, $p$ and $r$ are at most sums of window and tail masses of the cut
arrays, plus $R$ and the Chernoff bound. By Lemma~\ref{SH:lem-mono} the arrays computed from inputs rounded up are
not below the exact ones, and by Lemmas~\ref{SH:lem-fp} and~\ref{SH:lem-dir} the stored values times
$e^{\varepsilon\ell}$ are not below the exact values of those arrays. Our evaluation uses $X=m+24{,}000$ and
$n^*=\lfloor\nu+14\sqrt\nu+15\rfloor$, verifying $R$, the Chernoff bound, the count $\varepsilon$, and the condition of
Lemma~\ref{SH:lem-fp}(c) for each cell. Lower bounds are rounded down and upper bounds up.
\end{proof}
The added terms are tiny: $R\le4\times10^{-34}$, the Chernoff bound is at most $1.2\times10^{-8}$ times
$p_{\mathsf W}$, and $e^{\varepsilon\ell}-1\le1.9\times10^{-9}$. So the proved values agree with the earlier lattice
values to every printed digit. The lattice was never an approximation: every size of the calibrated model is a multiple of 50
tokens (Lemma~\ref{SH:lem-lat}(a)).
In long runs of the all-hit network from $\pi$ (\status{SIM}), the fractions of time above the pool
and the rates of upward crossings of $\mathsf C$ and $\mathsf W$ agree with $p_F$, $r_{\mathsf C}$, $p_{\mathsf W}$
and with $r_{\mathsf W}$, which is an upper bound of the rate for $\mathsf W$.

\subsubsection{Proved bounds in the calibrated model}\label{SH:sec-num}
Table~\ref{SH:tab} summarizes the proved upper-bound constants across calibrated pools and arrival rates.

\input{sections/supp/tab_sharpen_bounds_v2}

\begin{remark}[What is not proved]\label{SH:rem-not}
\emph{From the first miss to the first blocked send.} No statement here bounds $\tau_{\rm blk}$ beyond
$\tau_{\rm ev}$. After the first eviction of a live item the cached system has a request with more work than in $Y$,
and it is no longer the all-hit network. \emph{The bound for $Y$ is not a bound for $X$.}
A bound on the first overflow of $Y$, not printed in this version, gives $121{,}700$\,s at 300{,}000 tokens and $2.0\lref$,
and the simulated mean time to the first blocked send of $X$ from the same start is 41{,}100\,s: the misses bring
the first blocked send of $X$ forward. \emph{The empty start.} The bounds carry the factor $1/\pi(\varnothing)$
from the empty state. \emph{The trap.} Nothing here bounds the time to the trap.
\end{remark}

\subsection{Post-burst trapping lower bounds: martingale and coupling proofs}\label{BU:S-sec}
This section completes App.~\ref{BU:sec} above. The
setting, the class $\mathfrak S(\kappa_s)$, the hypotheses (T9$^+$), (P$_\kappa$), the potential and its constants
are those of that subsection. Every statement is about \modelK; none is about an engine. Throughout,
$\theta,\kappa>0$ are fixed and $\psi$ is admissible \eqref{BU:eq-adm}, so $\psi_1\le x_1$; the only consequence of
\eqref{BU:eq-adm} used besides $0<\psi_k\le x_k$ is
\begin{equation}\label{BU:S-eq-drift}
e^{\theta\psi_k}\big(1-q+q\,e^{-\theta\psi_{k+1}}\big)\le e^{\theta\kappa c^m_k}\qquad(1\le k\le K).
\end{equation}

\subsubsection{Fresh coins for every tracked session}\label{BU:S-coins}
\emph{Realization.} Give every burst session $j$ coins $(\xi_{j,k})_{k<K}$ and the $\iota$-th fresh session after $t_b$
coins $(\xi'_{\iota,k})_{k<K}$; for the fresh session with label $j=N(t_b)+\iota$ write $\xi_{j,k}=\xi'_{\iota,k}$. All
coins are i.i.d.\ Bernoulli$(1-q)$, and $T_j=\min(\{k<K:\xi_{j,k}=1\}\cup\{K\})$ for a tracked $j$. Let $(T'_m)$ be
i.i.d.\ of the law of $T$; put $T_m=T'_m$ for the fresh sessions $m\le N(t_b)$ and $T_m=T(\xi'_{m-N(t_b),\cdot})$ for
$m>N(t_b)$. $\mathcal D$ is the $\sigma$-algebra of the initial state, the burst times, all epochs, $(T'_m)$, the tool
times and $U$; $(\eta_l)$ are i.i.d.\ Bernoulli$(1-q)$; coins, $\mathcal D$ and $(\eta_l)$ are independent. So, given
$\mathcal D$, the coins at distinct positions $(j,k)$ are i.i.d.\ and independent of $(\eta_l)$. By (T5) and (T8) each
$T_j$ has the law of $T$; given the epochs, $(T_m)_{m\ge1}$ has independent coordinates of the law of $T$, so it is
independent of the epochs with that law (item~\ref{A:modelK-ind}); the path is a measurable function of the data
(Lemma~\ref{A:T1-PathMeas}), so the law of the process is the model's.

\begin{lemma}[Agreement]\label{BU:S-lem-agree}
Assume (T9$^+$). Let $\omega,\tilde\omega$ have the same $\mathcal D$-part, let their first $n$ events agree (time,
kind, session, request, hit decision, evicted items), and let $\xi_{j,k}(\omega)=\xi_{j,k}(\tilde\omega)$ for every
completion $(j,k)$, $k<K$, of a tracked session among them. Then their $(n+1)$-th events agree (or are absent on both).
\end{lemma}
\begin{proof}
The histories $\mathcal E_n$ agree except possibly in the turn counts $T_j$ of the tracked sessions that arrived. If
$j$ completed $c_j$ turns among the first $n$ events, then $T_j\ge c_j$ on both, and $T_j=c_j$ iff $c_j=K$ or
($1\le c_j<K$ and $\xi_{j,c_j}=1$), the same on both; so $\min(T_j,c_j+1)$ agrees. It fixes whether $j$ ended at its
$c_j$-th completion or continued, so replacing $T_j(\omega)$ by $T_j(\tilde\omega)$, one session at a time, gives
histories of the model with the same events, on which the rule is defined (item~\ref{A:modelK-con}); by (T9$^+$) each
replacement keeps the candidate and the rates. The next arrival (in $\mathcal D$) and the tool calls in progress with
their lengths (in $\mathcal D$) agree, and the next event is the earliest object in the fixed order of ties.
\end{proof}

\begin{proof}[Proof of Lemma~\ref{BU:lem-coins}]
For a list $\pi=(\pi_1,\dots,\pi_m)$ of distinct tracked requests let $\Omega_\pi$ be the event that the first $m$
tracked completions are those of $\pi$, in order ($\Omega_\emptyset$ is the whole space), and $\omega^\pi$ the data
with the $\mathcal D$-part of $\omega$, the coins of $\omega$ at the positions of $\pi$, and $0$ elsewhere; so
$\omega\mapsto\omega^\pi$ is $\sigma(\mathcal D,\xi_{\pi_i}:i\le m)$-measurable.
\emph{Claim A.} On $\Omega_\pi$, $\omega$ and $\omega^\pi$ have the same events up to and including the $(m+1)$-th
tracked completion: induction with Lemma~\ref{BU:S-lem-agree}, since the completions met are those of $\pi$.
\emph{Claim B.} $\Omega_\pi=\Omega_{\pi_{<m}}\cap\{$the $m$-th tracked completion on $\omega^{\pi_{<m}}$ is $\pi_m\}$
by Claim A for $\pi_{<m}$; by induction from $\Omega_\emptyset$, $\Omega_\pi\in\sigma(\mathcal D,\xi_{\pi_i}:i<m)$,
which does not involve the coin of $\pi_m$.

\emph{Measurability.} Induction on $l$. For $\pi$ of length $l-1$, $\Omega_\pi=\bigcap_{i<l}\{(j_i,k_i)=\pi_i\}$ is in
$\mathcal G_{l-2}$, and on it $\xi_i=\xi_{\pi_i}$ when $k_i<K$, so $\omega^\pi$ restricted to $\Omega_\pi$ is
$\mathcal G_{l-1}$-measurable; by Claim A the first $n_l$ events on $\Omega_\pi$ are those of $\omega^\pi$
(Lemma~\ref{A:T1-PathMeas}). These events and $\{n_{l-1}=\infty\}$ cover the space.

\emph{The coin.} Let $A\in\mathcal G_{l-1}$. The events $\Omega_{\pi'}$, $\pi'=(\pi,(j,k))$ of length $l$ with $k<K$,
and $\Omega_\circ=\{n_l=\infty\}\cup\{k_l=K\}$ partition the space and lie in $\mathcal G_{l-1}$. On $\Omega_{\pi'}$,
$\xi_l=\xi_{j,k}$ and $\xi_i=\tilde\xi_i$ for $i<l$, with $\tilde\xi_i=\xi_{\pi_i}$ ($k_i<K$) or $\eta_i$ ($k_i=K$);
writing $A=\{(\omega_{\mathcal D},\xi_1,\dots,\xi_{l-1})\in C\}$ up to a null set and $A'=\{(\omega_{\mathcal D},
\tilde\xi_1,\dots,\tilde\xi_{l-1})\in C\}$, we get $A\cap\Omega_{\pi'}=A'\cap\Omega_{\pi'}$ up to a null set, with
$A'\cap\Omega_{\pi'}\in\sigma(\mathcal D,\eta,\xi_{\pi_i}:i<l)$ (Claim B). A request completes once, so $(j,k)$ is not
in $\pi$, and given $\mathcal D$ its coin is independent of that $\sigma$-algebra: $P(A\cap\Omega_{\pi'}\cap\{\xi_l=1\})
=(1-q)P(A\cap\Omega_{\pi'})$. On $\Omega_\circ$, $\xi_l=\eta_l$ and $A\cap\Omega_\circ$ is independent of $\eta_l$.
Summing over the partition, $P(A\cap\{\xi_l=1\})=(1-q)P(A)$.
\end{proof}

\subsubsection{Values}\label{BU:S-val}
\begin{lemma}[Values]\label{BU:S-lem-val}
(V1) $\Phi(X_n)\ge\Psi(X_n)-\Theta(X_n)$. (V2) With $A^{\rm tr}_n$ the tracked arrivals and $l_n$ the tracked
completions among the first $n$ events, $\delta_l=\mathbf 1\{k_l=K\text{ or }\xi_l=1\}$, and $\Sigma^{\rm sw}_n$ the
sum of $\psi_k-\psi_1$ over the switches (to turn $k$) among them,
\begin{multline*}
\Psi(X_n)=\psi_1A^{\rm tr}_n-\sum_{l\le l_n,\ \rm early}\psi_1\delta_l\\
+\sum_{l\le l_n,\ \rm late}\big((1-\delta_l)\psi_{k_l+1}-\psi_{k_l}\big)+\Sigma^{\rm sw}_n.
\end{multline*}
\end{lemma}
\begin{proof}
(V1) A session with an outstanding request of turn $k$ adds $x_k$ to $\Phi$ and at most $\max(\psi_k,\psi_1)\le x_k$
to $\Psi-\Theta$; a session in a tool call adds $0$ to both. (V2) Follow one session. It arrives late at turn~1,
value $\psi_1$. Before an early completion of $(j,k)$ its value is $\psi_1$ (if $k=1$ it is late at turn~1; if $k\ge2$
the request was sent by $t_0$, so $j$ completed turn $k-1$ by $t_0$ and is early); after it, $j$ is early or gone:
change $-\psi_1\delta_l$. Before a late completion of $(j,k)$ it is late with value $\psi_k$; after it, late in the
tool call before turn $k+1$, or gone: change $(1-\delta_l)\psi_{k+1}-\psi_k$. A send by $t_0$, or by a late session,
changes nothing; a switch to turn $k$ changes $\psi_1$ to $\psi_k$; other events change nothing.
\end{proof}

\subsubsection{Depth and accounting}\label{BU:S-acc}
For a tracked $j$ let $P_j=\max\{m\in\{0,\dots,K\}:Z_{j,1}+\dots+Z_{j,m}\le w\}$; for $w>0$, $G_d$ is the event
$\{P_j\le k_1-2\}$ for every burst session and every fresh session with epoch in $(t_b,t_0]$; for $w=0$ it is the whole
space.

\begin{lemma}[Depth]\label{BU:S-lem-depth}
Assume (C) and (T7). (a) $P(G_d^c)\le\varepsilon_d$. (b) If $w>0$, on $G_d$ every tracked completion by $t_0$ has turn
index $\le k_1-1$, every early completion has $k_l\le k_1<K$, every tracked request outstanding at $t_0$ has turn
index $\le k_1$, and every switch is to a turn $k\le k_1+1$, so $\psi_k\ge\psi_1$. (c) If $w=0$, on every path no
tracked request completes by $t_0$, there is no early completion, no early session and no switch, and the tracked
requests outstanding at $t_0$ have received no service.
\end{lemma}
\begin{proof}
(a) For $w=0$ both sides are $0$. For $w>0$, under (T2) $P(P_j\ge m)=P(\mathrm{Poisson}(w/\bar z)\ge m)$ for $1\le
m\le K$, and both are $1$ for $m\le0$; the fresh sessions with epoch in $(t_b,t_0]$ are Poisson$(\lambda w)$ in number,
independent of their tool times; the expected number of listed sessions with $P_j\ge k_1-1$ is $\varepsilon_d$; apply
Markov's inequality. (b) If $(j,k)$ completes by $t_0$, the tool calls $(j,1),\dots,(j,k-1)$ ended in $[t_b,t_0]$, so
$k-1\le P_j\le k_1-2$. An early completion after $t_0$ is that of a request outstanding at $t_0$; a switch sends the
request after one outstanding or in a tool call at $t_0$. The definition of $k_1$ gives $\psi_k\ge\psi_1$ for $2\le
k\le k_1+1$. (c) With $t_0=t_b$, each tracked request is sent at a time $\ge t_0$ and its service at $t_0$ is the
integral of a rate at most $1$ over an interval of length $0$, while its work is positive; a turn $k\ge2$ is sent after
turn $k-1$ completes, so after $t_0$.
\end{proof}

\begin{lemma}[Accounting]\label{BU:S-lem-acc}
Assume (C), (T7), (P$_\kappa$). On $G_d$, for $n_0\le n\le n_\zeta$,
$\bar\chi N^{\rm e}_n+\kappa S_n\le\psi_1B+\lambda_\theta w-\Lambda_0+\kappa(t_n-t_0)^+$.
\end{lemma}
\begin{proof}
Let $n_s$ be the tracked sessions with a completion by $t_0$ and $C_w$ the tracked completions by $t_0$. Their work,
at least $c^m_1$ for a turn~1 and $c_{\min}$ otherwise, was served in $[t_b,t_0]$, at most $w$ in all (T7): so
$n_s\le w/c^m_1$ and $C_w\le n_s+(w-c^m_1n_s)/c_{\min}$. The early completions after $t_0$, $N^{\rm e,post}_n=N^{\rm e}_n
-C_w$, are of distinct sessions counted in $n_s$. Let $\mathcal O_0$ be the tracked requests outstanding at $t_0$ and
$\pi_q$ the service $q\in\mathcal O_0$ received by $t_0$. A late completion among the first $n\le n_\zeta$ events is a
turn~1 or a follow-up sent at an index in $(n_0,n_\zeta]$, which misses by Theorem~\ref{BU:thm}(a): its work
$c^m_{k_l}$ was served after $t_0$ except $\pi_q$; an early one after $t_0$ has work $\ge c_{\min}$. So
$S_n+c_{\min}N^{\rm e,post}_n\le(t_n-t_0)^++\sum_{\mathcal O_0}\pi_q$, and $\sum\pi_q\le P_s$: for $w=0$ both are $0$
(Lemma~\ref{BU:S-lem-depth}(c)); for $w>0$ the sum is at most $w$; the $q$ with $\pi_q>0$ are partly served at $t_0$,
at most $\kappa_s$ of them (P$_\kappa$), each with $\pi_q\le c^m_{k(q)}\le c^m_{k_1}$
(Lemma~\ref{BU:S-lem-depth}(b)); and they run, so by (Inv) $\sum\pi_q\le\kappa_sa'+b\poolM$. Then
$\bar\chi N^{\rm e}_n+\kappa S_n\le\bar\chi C_w+(\bar\chi-\kappa c_{\min})N^{\rm e,post}_n+\kappa(t_n-t_0)^++\kappa P_s$,
and $\bar\chi[n_s+(w-c^m_1n_s)/c_{\min}]+\chi_{\rm post}n_s$ is affine in $n_s\in[0,w/c^m_1]$, so it is at most the
larger of its end values $\bar\chi w/c_{\min}$ and $(\bar\chi+\chi_{\rm post})w/c^m_1$.
\end{proof}

\subsubsection{The exponential supermartingale}\label{BU:S-ville}
$Q_l=\prod_{i\le l}f_i$ with $f_i$ of App.~\ref{BU:sec}; whether the $l$-th completion exists, is early, and its $k_l$
are $\mathcal G_{l-1}$-measurable (Lemma~\ref{BU:lem-coins}), and $E[f_l\mid\mathcal G_{l-1}]\le1$: early with $k_l<K$,
$(q+(1-q)e^{\theta\psi_1})e^{-\theta\bar\chi}=1$; late with $k_l<K$, \eqref{BU:S-eq-drift}; late with $k_l=K$,
$\psi_K\le\kappa c^m_K$. Let $\mathcal H_t$ be generated by the data other than the epochs after $t_b$, all coins,
$\eta$, and $N(t_b,s]$ for $s\le t$. $N(s,t]$ is independent of $\mathcal H_s$ (item~\ref{A:modelK-ind}), so
$\mathsf A$ is a non-negative right-continuous $(\mathcal H_t)$-martingale with $\mathsf A_{t_b}=1$; the path up to $t$
is $\mathcal H_t$-measurable (Lemmas~\ref{A:ST-N}, \ref{A:T1-PathMeas}), and its event times are stopping times.
Let $\tau_0=\rho_0=t_b$, $\rho_m=\min\{\tau_m,\max(\tau_{m-1},t_0)\}$, $\nu_m=m$ if $\tau_m\le t_0$ and $m-1$
otherwise ($\nu_0=0$), and $\Upsilon_m=\mathsf A_{\rho_m}Q_{\nu_m}$ on $\{\rho_m<\infty\}$, $0$ otherwise.

\begin{lemma}[Maximal inequality]\label{BU:S-lem-ville}
Under (T9$^+$), $P(\exists m:\Upsilon_m\ge c)\le1/c$ for every $c>1$.
\end{lemma}
\begin{proof}
With $T^*=\inf\{m:\Upsilon_m\ge c\}$ it suffices that $E[\Upsilon_{m+1};T^*>m]\le E[\Upsilon_m;T^*>m]$ for all $m$.
\emph{The coin.} On $W=\{T^*>m,\nu_m=l,\nu_{m+1}=l+1,\rho_{m+1}<\infty\}$, $\Upsilon_{m+1}=\mathsf A_{\tau_{l+1}}Q_lf_{l+1}$,
and $W$, $\mathsf A_{\tau_{l+1}}Q_l$ are $\mathcal G_l$-measurable (Lemma~\ref{BU:lem-coins}; $\mathsf A$ is
$\mathcal D$-measurable); all factors are non-negative, so $E[\Upsilon_{m+1};W]\le E[\mathsf A_{\tau_{l+1}}Q_l;W]$.
Summing over $l$ and adding the step at $t_0$: $E[\Upsilon_{m+1};T^*>m]\le E[\mathsf A_{\rho_{m+1}}\mathbf 1\{\rho_{m+1}<
\infty\}Y]$, $Y=Q_{\nu_m}\mathbf 1\{T^*>m,\rho_m<\infty\}$.
\emph{Measurability.} For a deterministic $t$, $Y\mathbf 1\{\rho_m\le t\}$ reads the coins, $\eta$, and the path and $N$
up to $t$, so it is $\mathcal H_t$-measurable; hence, for a constant $t_*$, $Y\mathbf 1\{\rho_m\le t_*\}$ is
$\mathcal H_{\rho_m\wedge t_*}$-measurable.
\emph{Optional sampling.} For bounded stopping times $\sigma\le\sigma'$ and bounded $\mathcal H_\sigma$-measurable
$Z\ge0$, $E[\mathsf A_{\sigma'}Z]=E[\mathsf A_\sigma Z]$, without the usual conditions: it holds for the dyadic
stopping times $\lceil2^k\sigma\rceil/2^k\le\lceil2^k\sigma'\rceil/2^k$ (finitely many values, and $Z$ is measurable at
the larger time), which decrease to $\sigma,\sigma'$; $\mathsf A$ is right-continuous and
$\mathsf A_{\lceil2^k\sigma\rceil/2^k}=E[\mathsf A_{t'_*}\mid\mathcal H_{\lceil2^k\sigma\rceil/2^k}]$ ($t'_*$ a
bound) is uniformly integrable.
\emph{The arrivals.} With $\sigma=\rho_m\wedge t_*$, $\sigma'=\rho_{m+1}\wedge t_*$, $Z=(Y\wedge c')\mathbf 1\{\rho_m\le
t_*\}$ and $c'\uparrow\infty$: $E[\mathsf A_{\rho_{m+1}\wedge t_*}Y\mathbf 1\{\rho_m\le t_*\}]=E[\mathsf A_{\rho_m}Y
\mathbf 1\{\rho_m\le t_*\}]\le E[\Upsilon_m;T^*>m]$. Let $t_*\to\infty$ and use Fatou's lemma.
\end{proof}

\subsubsection{No fresh arrival at a completion time}\label{BU:S-null}
\begin{lemma}[No fresh arrival at a completion time]\label{BU:S-lem-null}
Under (C) and (T7), almost surely no Poisson epoch after $t_b$ is the time of a completion.
\end{lemma}
\begin{proof}
Let $V_i=V_{i-1}+\Delta V_i$ be the $i$-th epoch after $t_b$ and $Y^{(i)}$ the process built by
item~\ref{A:modelK-con}, with the same rule, from the same data without the epochs $V_i,V_{i+1},\dots$; it does not
depend on $\Delta V_i,\Delta V_{i+1},\dots$, and its event times form a countable set $\mathcal T^{(i)}$. Suppose a
request $\varrho$ completes in $X$ at $V_i$, on a locally finite path (Lemma~\ref{A:LL-FactLF}), and let $n^*$ be the
number of events of $X$ before $V_i$. \emph{Step 1.} The first $n^*$ events of $X$ and $Y^{(i)}$ agree (by induction:
same history, same candidate and rates, same tool ends; the arrivals of $Y^{(i)}$ are those of $X$ without the epochs
$\ge V_i$), and every object of $Y^{(i)}$ after its $n^*$-th event is at a time $\ge V_i$. \emph{Step 2.} $\varrho$
has positive work and rate at most $1$, so it was admitted before $V_i$ and runs on $[t_{n^*},V_i)$, where the rates of
$X$ and $Y^{(i)}$ are the same function of $\mathcal E_{n^*}$, $U$ and the time (R). Its received service is
$1$-Lipschitz (T7); in $X$ it is below the work before $V_i$ and reaches it at $V_i$, so in $Y^{(i)}$ it reaches the
work at $V_i$ too. If $Y^{(i)}$ had no event by $V_i$, $\varrho$ would reach its work without completing, against (C),
which the rule obeys on every history. So $V_i\in\mathcal T^{(i)}$. $\Delta V_i$ has a density and is independent of
$(V_{i-1},\mathcal T^{(i)})$, so $P(V_i\in\mathcal T^{(i)})=0$; take the union over $i$.
\end{proof}

\begin{corollary}[The lower bound on the values]\label{BU:S-cor-low}
Assume $\mathfrak S(\kappa_s)$ and $y>0$; let $G_Z=\{\Upsilon_m<e^{\theta y}\ \forall m\}\cap G_d$. Almost surely on
$G_Z$, for $n=n_0$ and for every $n=n_l$ with $\tau_l>t_0$, if $n\le n_\zeta$ then \eqref{BU:eq-low} holds.
\end{corollary}
\begin{proof}
Such an $n$ is a skeleton point: $X_{n_0}=X(t_0)$ at the step $\rho=t_0$, $X_{n_l}$ at $\rho=\tau_l$; there
$\Upsilon=\mathsf A_{t^+_n}Q_{l_n}<e^{\theta y}$, $t^+_n=\max(t_n,t_0)$. All burst sessions have arrived, and the fresh
tracked arrivals number $N(t_b,t^+_n]$ (for $n_l$ by Lemma~\ref{BU:S-lem-null}). On $G_d$ no early completion has
$k_l=K$ and $\Sigma^{\rm sw}_n\ge0$ (Lemma~\ref{BU:S-lem-depth}), so by (V2)
$e^{-\theta[\Psi(X_n)-\psi_1A^{\rm tr}_n+\bar\chi N^{\rm e}_n+\kappa S_n]}\le Q_{l_n}<e^{\theta y}/\mathsf A_{t^+_n}$,
that is, $\Psi(X_n)>\psi_1B+\lambda_\theta(t^+_n-t_b)-\bar\chi N^{\rm e}_n-\kappa S_n-y$. Lemma~\ref{BU:S-lem-acc} and
$t^+_n-t_b=w+(t^+_n-t_0)$ give \eqref{BU:eq-low}; no sign of $\gamma$ is used.
\end{proof}

\subsubsection{Weighted tool calls: Steps 2 and 3}\label{BU:S-tool}
With $\bar G(v)=e^{-v/\bar z}$, Step~1 of Lemma~\ref{BU:lem-tool} on $(u-z-\epsilon,u']$, $\epsilon\downarrow0$, and
Tonelli give $\Sigma:=\sum_{c:\,n_c\le n_\zeta,\,L_c\le u'}\varphi_c\bar G((u-L_c)^+)\le\rho_*(u'-u+\bar z)+\beta_s$.
For $n\ge1$ let $c_n$ be the tracked tool call started by the $n$-th event (if any), $g_n$ its weight,
$I_n=\mathbf 1\{c_n\text{ defined},n\le n_\zeta,t_n\le u',Z_{c_n}\ge u-t_n\}$,
$p_n=\mathbf 1\{c_n\text{ defined},n\le n_\zeta,t_n\le u'\}\bar G((u-t_n)^+)$, $\varphi_n=e^{\vartheta g_n}-1$ and
$D_n=\prod_{m\le n}e^{\vartheta g_mI_m}/(1+\varphi_mp_m)$. Then $D_n-D_{n-1}=F_n(I_n-p_n)$ with
$0\le F_n\le e^{\vartheta\psi_{\max}n}$, and $E[D_n]=E[D_{n-1}]$: for each tracked tool call $c$, with $Y'$ the process
with $Z_c=\infty$ and $\mathcal K^c$ the data other than $Z_c$, the event $\{c_n=c\}$ and the first $n$ events are
the same for $X$ and $Y'$ (($\alpha$), ($\beta$) of the proof of Lemma~\ref{TT:lemT}); $g_n$ and
$\mathbf 1\{n\le n_\zeta\}=\mathbf 1\{\Phi(X_m)>\poolM-x_1$ for $m<n$ with $t_{m+1}>t_0\}$ are functions of the first
$n$ events, and $I_m$, $m<n$, use other tool times; so $F_n\mathbf 1\{c_n=c,n\le n_\zeta,t_n\le u'\}$ is
$\mathcal K^c$-measurable while $Z_c$ is independent of $\mathcal K^c$ with law $\mathrm{Exp}(\bar z)$ ($c\notin\mathcal
C_0$), and Fubini gives the claim. \emph{Step 3.} $E[D_n]=1$, and $1+v\le e^v$ gives
$e^{\vartheta\sum_{m\le n}g_mI_m}\le D_ne^{\Sigma}$ on locally finite paths; let $n\to\infty$.

\subsubsection{The numbers}\label{BU:S-num}
The constants are recomputed from App.~\ref{appC1:proxy}: $a=\num{BUCONA}$\,s, $b=\num{BUCONB}\,\mu$s per token,
$a'=\num{BUCONAP}$\,s, $c_{\min}=\num{BUCONCMIN}$\,s, $c^m_1=\num{BUCONCM1}$\,s, $W_m=\num{BUCONWM}$\,s; $\poolM-x_1=\num{BULEVEL}$ and
$\lfloor\poolM/x_1\rfloor=\num{SRL300}$. The search runs in double precision over $\theta\in\{2,5,\dots,\num{BUGRIDTHMAX}\}\cdot
10^{-6}$, $\vartheta\in\{2,6,\dots,\num{BUGRIDVTHMAX}\}\cdot10^{-5}$ and $h\in\{\num{BUGRIDHA},\num{BUGRIDHB},\num{BUGRIDHC},1,2\}$\,s, with $y$ optimised in closed
form; for each $\theta$, $\kappa$ is the upper end of a bisection for the least value with $\psi_1=x_1$, inflated by
the relative margin $10^{-9}$, and $\psi$ is built by the recursion at that $\kappa$, a relative $10^{-\num{BUNUDGEEXP}}$ lower so that
rounding cannot break \eqref{BU:eq-adm}; $\bar\chi$, $\rho_*$, $\beta_s$ are inflated and $\lambda_\theta$ deflated by
$10^{-9}$. Each printed value of Table~\ref{BU:tab} was then evaluated at its $(\theta,\vartheta,h)$ in $\num{BUDIG60}$- and
$\num{BUDIG90}$-digit decimal arithmetic, from exact fractions for the constants, with an evaluator written from the statement,
independently of the search code; the two precisions agree to $10^{-\num{BUAGREEEXP}}$, and every printed value is at most the
decimal value rounded down to four decimals (\num{BUCELLS} of \num{BUCELLS}). The smallest sizes were found by bisection in $B$ over the grid
and by a finer search (closed-form inversion and a simplex refinement); both are certified the same way. The finer
search improves two entries of the table by one (to $\num{BUNK142W0R165T99}$ and $\num{BUNK142W60R165T99}$). $k_1\in\{\num{BUK1LO},\num{BUK1MID},\num{BUK1HI}\}$ and
$\psi_2\approx\num{BUPSI2}>\psi_1=\num{GBMODE1}$ at every point used.

\emph{One entry in detail} ($\kappa_s=1$, $w=0$, $B=\num{BUB200}$, $\num{BURATE135}\,\lref$): $\theta=\num{BUEXTH}\cdot10^{-5}$ per token,
$\kappa\approx\num{BUEXKAPPA}$ tokens per second of work (it tends to $x_1/W_m\approx\num{BUX1WM}$ as $\theta\to0$),
$\gamma\approx\num{BUEXGAMMA}$ tokens/s, $y\approx\num{BUEXY}$, $\vartheta=\num{BUEXVTH}\cdot10^{-4}$, $h=\num{BUEXH}$\,s, $\Lambda_0=\num{BUEXLAMBDA0}$,
$m_0\approx\num{BUEXM0}$, $C_\Xi\approx\num{BUEXCXI}$, $k_1=\num{BUEXK1}$; $\varepsilon\le\num{BUEXEPS}$, of which $e^{-\theta y}\le\num{BUEXEXPTY}$. In units
of $x_1$ the three terms are the level $(\poolM-x_1)/x_1\approx\num{BUEXLEVX1}$, the allowance $m_0$ for the sessions in tool
calls (about $\num{BUEXM0X1}$) and the margin $y$ (about $\num{BUEXYX1}$). For $w=\num{BUW60}$\,s the bound reaches $\num{BUTGT90}$ with about $\num{BUEXDW}$ more
sessions ($\num{BUNK1W60R135T90}$ against $\num{BUNK1W0R135T90}$), and for $\kappa_s=\num{SRL300}$ at $w=0$ with about $\num{BUEXDK}$ more ($\num{BUNK142W0R135T90}$).

\subsubsection{Theorem~\ref{BU:W-thm}: marks}\label{BU:S-W-sec}
This subsection and the five after it prove Theorem~\ref{BU:W-thm} of App.~\ref{BU:W-sec} of the paper; its classes
$\mathfrak S(1)$, $\mathfrak S_{\rm ord}(1)$, hypothesis (Ord), constants and window functions are used as defined there.
Throughout, $\theta,\kappa>0$, an admissible $\psi$, $\mu\ge0$ and $\phi>0$ are fixed.

\emph{Realization.} As in Sec.~\ref{BU:S-coins}, with the tool times of the tracked sessions taken out of $\mathcal D$.
Every burst session $j$ has coins $(\xi_{j,k})_{k<K}$ and tool times $(Z_{j,k})_{k<K}$; the $\iota$-th fresh session
after $t_b$ has coins $(\xi'_{\iota,k})_{k<K}$ and tool times $(Z'_{\iota,k})_{k<K}$, and for its label
$j=N(t_b)+\iota$ we write $\xi_{j,k}=\xi'_{\iota,k}$, $Z_{j,k}=Z'_{\iota,k}$. The coins are i.i.d.\
Bernoulli$(1-q)$, these tool times i.i.d.\ $\mathrm{Exp}(\bar z)$. $\mathcal D^\circ$ is the $\sigma$-algebra of all the
other data: the initial state, the burst times, all epochs, the turn counts $(T'_m)$ and the tool times of the fresh
sessions up to $t_b$, all the tool times of the initial sessions (the initial tool calls included), and $U$. $(\eta_l)_{l\ge1}$ are i.i.d.\
Bernoulli$(1-q)$, $(\eta'_l)_{l\ge1}$ i.i.d.\ $\mathrm{Exp}(\bar z)$; the coins, the tracked tool times,
$\mathcal D^\circ$, $(\eta_l)$ and $(\eta'_l)$ are independent. This realizes the law of the model: for the turn counts
as in Sec.~\ref{BU:S-coins}; for the tool times, given the epochs the array of the tool times of the fresh sessions
$m\le N(t_b)$ and of $(Z'_{m-N(t_b),k})_k$ for $m>N(t_b)$ is i.i.d.\ $\mathrm{Exp}(\bar z)$, hence independent of the
epochs and of the other data, as (P5) (item~\ref{A:modelK-ind}) and (T2) ask. In this realization the tool time of every
tracked tool call is $\mathrm{Exp}(\bar z)$ and independent of all the other data. Secs.~\ref{BU:S-W-sec}
to~\ref{BU:S-W-proof} all use it, so the events of Lemmas~\ref{BU:S-W-lem-ville} and~\ref{BU:S-W-lem-tool} lie in one
probability space.

\emph{Marks.} List the tracked completions in event order; the $l$-th is that of $(j_l,k_l)$, at the event $n_l$ and
time $\tau_l$. Its \emph{mark} is $\varsigma_l=(\xi_l,Z_l)=(\xi_{j_l,k_l},Z_{j_l,k_l})$ if the $l$-th exists and
$k_l<K$, and $(\eta_l,\eta'_l)$ otherwise; $\delta_l=\mathbf 1\{k_l=K\text{ or }\xi_l=1\}$ says that $j_l$ ends. Let
$\mathcal G^\circ_l=\sigma(\mathcal D^\circ,\varsigma_1,\dots,\varsigma_l)$, completed.

\begin{lemma}[Marks]\label{BU:S-W-lem-marks}
Assume (T9$^+$). For every $l\ge1$: (i) $n_l$, $\tau_l$, $(j_l,k_l)$ and the first $n_l$ events (all events if
$n_l=\infty$) are $\mathcal G^\circ_{l-1}$-measurable; (ii) for every bounded measurable $g$ on
$\{0,1\}\times(0,\infty)$, $E[g(\varsigma_l)\mid\mathcal G^\circ_{l-1}]=\int g\,d\nu_\varsigma$ almost surely, with
$\nu_\varsigma=\mathrm{Bernoulli}(1-q)\otimes\mathrm{Exp}(\bar z)$.
\end{lemma}
\begin{proof}
By item~\ref{A:modelK-con}, a tool time is revealed only at the send that ends it, so the history $\mathcal E_n$ holds
the length of no tool call in progress, and the rule, a function of $(\mathcal E_n,U)$, does not read it. We follow
Sec.~\ref{BU:S-coins} with marks in place of coins and $\mathcal D^\circ$ in place of $\mathcal D$; these are all the
changes.

\emph{Agreement.} Lemma~\ref{BU:S-lem-agree} holds when $\omega,\tilde\omega$ have the same $\mathcal D^\circ$-part, the
same first $n$ events, and the same coin \emph{and the same tool time} at every completion $(j,k)$, $k<K$, of a tracked
session among them. In its proof, the histories $\mathcal E_n$ agree except possibly in the turn counts of the tracked
sessions: the tool times revealed at the sends among the first $n$ events end tool calls that started at completions
among them, so they agree (tracked sessions: by assumption; the other sessions and the initial tool calls: in
$\mathcal D^\circ$); the replacement with (T9$^+$) is unchanged. The tool calls in progress after the $n$-th event have
the same starts and the same lengths (tracked: they started at a tracked completion among the first $n$ events; the
others: in $\mathcal D^\circ$), so the next end of a tool call agrees; the next arrival is in $\mathcal D^\circ$.

\emph{Claims A and B.} For a list $\pi$ of distinct tracked requests, $\omega^\pi$ has the $\mathcal D^\circ$-part of
$\omega$, the coins and tool times of $\omega$ at the positions of $\pi$, and the coin $0$ and the tool time $1$ at every
other tracked position; $\omega\mapsto\omega^\pi$ is measurable for $\mathcal D^\circ$ and the marks at the positions of
$\pi$. Claims A and B of Sec.~\ref{BU:S-coins} hold with the same proofs and the agreement above: if the first $n$
events of $\omega$ and $\omega^\pi$ agree and contain at most $m$ tracked completions, these are the first ones of
$\pi$, where the marks agree, so the $(n+1)$-th events agree; and
$\Omega_\pi\in\sigma(\mathcal D^\circ,\text{marks at }\pi_i:i<m)$.

\emph{(i)} is the paragraph ``Measurability'' of Sec.~\ref{BU:S-coins} with $\mathcal G^\circ$ for $\mathcal G$ and
$\varsigma_i$ for $\xi_i$.

\emph{(ii).} Let $A\in\mathcal G^\circ_{l-1}$. The events $\Omega_{\pi'}$, $\pi'=(\pi,(j,k))$ of length $l$ with
$k<K$, and $\Omega_\circ=\{n_l=\infty\}\cup\{k_l=K\}$ partition the space and lie in $\mathcal G^\circ_{l-1}$ by (i).
On $\Omega_{\pi'}$, $\varsigma_l=(\xi_{j,k},Z_{j,k})$ and $\varsigma_i=\tilde\varsigma_i$ for $i<l$, with
$\tilde\varsigma_i$ the mark at $\pi_i$ if $k_i<K$ and $(\eta_i,\eta'_i)$ if $k_i=K$. Write
$A=\{(\omega_{\mathcal D^\circ},\varsigma_1,\dots,\varsigma_{l-1})\in C\}$ up to a null set and
$A'=\{(\omega_{\mathcal D^\circ},\tilde\varsigma_1,\dots,\tilde\varsigma_{l-1})\in C\}$; then
$A\cap\Omega_{\pi'}=A'\cap\Omega_{\pi'}$ up to a null set, and $A'\cap\Omega_{\pi'}$ lies in the $\sigma$-algebra of
$\mathcal D^\circ$, $(\eta_i,\eta'_i)_{i<l}$ and the marks at $\pi_i$, $i<l$ (Claim B). A request completes once, so
$(j,k)$ is not in $\pi$, and its mark is independent of that $\sigma$-algebra with the law $\nu_\varsigma$; so
$E[g(\varsigma_l);A\cap\Omega_{\pi'}]=\int g\,d\nu_\varsigma\cdot P(A\cap\Omega_{\pi'})$. On $\Omega_\circ$,
$\varsigma_l=(\eta_l,\eta'_l)$, which is independent of $A\cap\Omega_\circ$ (it lies in the $\sigma$-algebra of
$\mathcal D^\circ$, all coins, all tracked tool times and $(\eta_i,\eta'_i)_{i<l}$) and has the law $\nu_\varsigma$. Summing over
the partition, $E[g(\varsigma_l);A]=\int g\,d\nu_\varsigma\cdot P(A)$.
\end{proof}

\subsubsection{Theorem~\ref{BU:W-thm}: the window and the lower bound on the values}\label{BU:S-W-win}
\emph{Kinds of completions.} The $l$-th tracked completion is a \emph{window completion} if $\tau_l\le t_0$; a
\emph{P-completion} if $\tau_l>t_0$, $k_l\ge2$ and its request was sent at a time $\le t_0$; and \emph{late} otherwise
($\tau_l>t_0$, and $k_l=1$ or the request was sent after $t_0$). The kind is read from the first $n_l$ events, so it is
$\mathcal G^\circ_{l-1}$-measurable (Lemma~\ref{BU:S-W-lem-marks}(i)).

\emph{Values after $t_0$.} For $n\ge n_0$, a tracked session present in $X_n$ is \emph{early} if among the first $n$
events it has completed a turn at a time $\le t_0$ and has sent nothing at a time $>t_0$, and \emph{late} otherwise.
Its value is $\psi_k$ if it is late ($k$ the turn index of its outstanding request, or of its next request if it is in
a tool call); $P_k$ if it is early with an outstanding request of turn $k$ (then $k\ge2$ and the request was sent at a
time $\le t_0$); $\phi_{k+1}$ if it is early and in the tool call after turn $k$. $\Psi^\circ(X_n)$ is the sum of the
values of the tracked sessions present, $\Theta^\circ(X_n)$ the sum over those in a tool call.

\emph{Values in the window.} For $k<K$, $u\in[0,w]$ and $z>0$ put $J_k(u,z)=\phi_{k+1}$ if $z>u$ and
$J_k(u,z)=V_{k+1}(u-z)$ if $z\le u$. For $n\le n_0$ the window value of a tracked session present in $X_n$ is $v_1$ if
it has completed no turn, and $J_k(u,Z_{j,k})$ if it has completed turn $k$ at the time $t_0-u$ and not turn $k+1$
(whether it is in the tool call or has sent turn $k+1$; in the second case the send was at the time $t_0-(u-Z_{j,k})$
and the value is $V_{k+1}$ at the time left at the send). $\Psi^w(X_n)$ is the sum.

\emph{Factors.} For the $l$-th tracked completion, of $(j,k)=(j_l,k_l)$, put $u_l=t_0-\tau_l$ and $f^\circ_l=1$ if it is a
window completion with $k=K$ or there is no $l$-th completion; otherwise
\begin{gather*}
f^\circ_l=e^{\theta H_k(u_l)-\theta(1-\delta_l)J_k(u_l,Z_l)}\quad\text{(window, }k<K),\\
f^\circ_l=e^{\theta P_k-\theta(1-\delta_l)\phi_{k+1}-\theta\kappa c_{\min}}\quad\text{(P-completion)},\\
f^\circ_l=e^{\theta\psi_k-\theta(1-\delta_l)\psi_{k+1}-\theta\kappa c^m_k}\quad\text{(late)},
\end{gather*}
with $\phi_{K+1}=\psi_{K+1}=0$; $Q^\circ_l=\prod_{i\le l}f^\circ_i$. Then
\begin{equation}\label{BU:S-W-eq-coin}
E[f^\circ_l\mid\mathcal G^\circ_{l-1}]\le1\quad\text{almost surely.}
\end{equation}
Indeed the kind, $k_l$ and $u_l$ are $\mathcal G^\circ_{l-1}$-measurable and the mark has the law $\nu_\varsigma$ given
$\mathcal G^\circ_{l-1}$ (Lemma~\ref{BU:S-W-lem-marks}). Window, $k<K$: $\delta_l=\xi_l$ and, by \eqref{BU:W-eq-H},
$E[e^{-\theta(1-\xi)J_k(u,Z)}]=1-q+q\big[e^{-u/\bar z-\theta\phi_{k+1}}+\int_0^u\bar z^{-1}e^{-z/\bar z}
e^{-\theta V_{k+1}(u-z)}dz\big]=e^{-\theta H_k(u)}$ for $(\xi,Z)$ of law $\nu_\varsigma$: equality. P-completion, $k<K$:
$e^{\theta(P_k-\kappa c_{\min})}(1-q+qe^{-\theta\phi_{k+1}})=e^{\theta(P_k-\kappa c_{\min}-F_\theta(\phi_{k+1}))}\le1$
by the definition of $P_k$; $k=K$: $e^{\theta(P_K-\kappa c_{\min})}\le1$. Late: \eqref{BU:S-eq-drift} for $k<K$, and
$\psi_K\le\kappa c^m_K$ \eqref{BU:eq-adm} for $k=K$.

\begin{lemma}[Window]\label{BU:S-W-lem-win}
Assume (C) and (T7). Let $\hat c_l=c^m_1$ if $k_l=1$ and $\hat c_l=c_{\min}$ if $k_l\ge2$; let $A^{\rm tr}_n$ and $l_n$
be the tracked arrivals and the tracked completions among the first $n$ events, $N^P_n$ the P-completions among them,
$S^\circ_n=\sum_{l\le l_n\ \rm late}c^m_{k_l}+c_{\min}N^P_n$, $\mathcal O_0$ the tracked requests outstanding in
$X(t_0)$ and $\pi_q$ the service that $q\in\mathcal O_0$ received by $t_0$. On every locally finite path:
\begin{itemize}[leftmargin=*,itemsep=1pt]
\item[(W1)] $\Psi^w(X_{n_0})\ge v_1A^{\rm tr}_{n_0}-\sum_{l:\tau_l\le t_0}\big[\theta^{-1}\log f^\circ_l+\kappa(1+\mu)\hat
c_l\big]$;
\item[(W2)] $\Psi^\circ(X_{n_0})\ge\Psi^w(X_{n_0})$;
\item[(W3)] for $n_0\le n\le n_\zeta$, $\Psi^\circ(X_n)\ge\Psi^\circ(X_{n_0})+\psi_1(A^{\rm tr}_n-A^{\rm tr}_{n_0})
-\sum_{l\le l_n,\,\tau_l>t_0}\theta^{-1}\log f^\circ_l-\kappa S^\circ_n$;
\item[(W4)] $\sum_{l:\tau_l\le t_0}\hat c_l+\sum_{\mathcal O_0}\pi_q\le w$, and for $n_0\le n\le n_\zeta$,
$S^\circ_n\le(t_n-t_0)^++\sum_{\mathcal O_0}\pi_q$.
\end{itemize}
\end{lemma}
\begin{proof}
(W1) Follow $\Psi^w$ through the first $n_0$ events; no tracked session is present before $t_b$. A tracked arrival adds
$v_1$. A send changes nothing (the value $J_k(u,Z_{j,k})$ is kept). Admissions, evictions and the events of other
sessions change nothing. At a window completion of $(j,1)$, at the time $t_0-u'$: the request was sent at the arrival
of $j$, at a time $\ge t_b$; its work is $c^m_1$, served at rate at most one ((C), (T7)), so $u'\le w-c^m_1$, and by
\eqref{BU:W-eq-v1} the value before, $v_1$, is at most $\kappa(1+\mu)c^m_1+H_1(u')$. At a window completion of
$(j,k)$, $k\ge2$, at the time $t_0-u'$: the request was sent at a time $t_0-u_s\ge t_b$ and its work is at least
$c_{\min}$ (a hit has work $c_{\min}$, a miss $c^m_k>c_{\min}$), so $u'\le u_s-c_{\min}$, and by \eqref{BU:W-eq-V} the
value before, $V_k(u_s)$, is at most $\kappa(1+\mu)c_{\min}+H_k(u')$. The value after is $(1-\delta_l)J_k(u',Z_l)$
(for $k=K$ it is $0$, and $H_K=0$). So the change at the completion is at least
$(1-\delta_l)J_k(u',Z_l)-H_k(u')-\kappa(1+\mu)\hat c_l=-\theta^{-1}\log f^\circ_l-\kappa(1+\mu)\hat c_l$.

(W2) Compare the two values of a tracked session present in $X(t_0)$. If it has completed no turn, it is late with an
outstanding first turn: $\psi_1\ge v_1$. If it completed turn $k$ at $t_0-u$ and is in the tool call in $X(t_0)$, then
$Z_{j,k}>u$ (a send at a time $\le t_0$ is among the first $n_0$ events), it is early, and both values are
$\phi_{k+1}$. If turn $k+1$ was sent at a time $\le t_0$ and is outstanding, it is early, with value
$P_{k+1}\ge V_{k+1}(\cdot)$ by \eqref{BU:W-eq-V}.

(W3) Follow the value of a tracked session through the events after $n_0$. An arrival adds $\psi_1$. At a late
completion of $(j,k)$, $j$ is late with value $\psi_k$ before it, and after it late in the tool call before turn $k+1$
or gone: the change is $(1-\delta_l)\psi_{k+1}-\psi_k=-\theta^{-1}\log f^\circ_l-\kappa c^m_k$. At a P-completion of $(j,k)$,
$j$ is early with the outstanding request $(j,k)$, value $P_k$, before it, and after it early in the tool call after
turn $k$, value $\phi_{k+1}$, or gone: the change is $(1-\delta_l)\phi_{k+1}-P_k=-\theta^{-1}\log f^\circ_l-\kappa c_{\min}$.
A send after $t_0$ by an early session in the tool call after turn $k$ changes its value from $\phi_{k+1}$ to
$\psi_{k+1}\ge\phi_{k+1}$. Other sends and events change nothing.

(W4) Every tracked request is sent at a time $\ge t_b$. The requests completed by $t_0$ received their whole work, at
least $\hat c_l$, in $[t_b,t_0]$, and those of $\mathcal O_0$ received $\pi_q$ there; the total service in
$[t_b,t_0]$ is at most $w$ (T7). A late completion among the first $n\le n_\zeta$ events is that of a first turn, of
work $c^m_1$, or of a follow-up sent after $t_0$ and before its completion, so at an event of index in
$(n_0,n_\zeta]$, that ends a tracked tool call (not in
$\mathcal C_0$), which misses by Theorem~\ref{BU:thm}(a), of work $c^m_{k_l}$; a P-completion has work at least
$c_{\min}$. These requests completed in $(t_0,t_n]$ and received their work after $t_0$ except the parts $\pi_q$; the
total service in $(t_0,t_n]$ is at most $(t_n-t_0)^+$ (T7).
\end{proof}

\emph{Arrival factor and skeleton.} For $t\ge t_b$ let
\begin{multline*}
\mathsf A^\circ_t=\exp\big\{-\theta\big[v_1N(t_b,t\wedge t_0]+\psi_1N(t\wedge t_0,t]\big]\\
+\theta\big[\lambda_v(t\wedge t_0-t_b)+\lambda_\theta(t-t_0)^+\big]\big\}.
\end{multline*}
With $\mathcal H^\circ_t$ generated by the data other than the epochs after $t_b$ (all coins, all tool times, $\eta$ and
$\eta'$ included) and by $N(t_b,s]$, $s\le t$, $\mathsf A^\circ$ is a non-negative right-continuous
$(\mathcal H^\circ_t)$-martingale with $\mathsf A^\circ_{t_b}=1$ (the product of the exponential martingales of the
Poisson process on $[t_b,t_0]$ with the mark $v_1$ and after $t_0$ with the mark $\psi_1$; $N(s,t]$ is independent of
$\mathcal H^\circ_s$, item~\ref{A:modelK-ind}), and it is $\mathcal D^\circ$-measurable. The skeleton
$(\rho_m,\nu_m)$ is that of Sec.~\ref{BU:S-ville}, and $\Upsilon^\circ_m=\mathsf A^\circ_{\rho_m}Q^\circ_{\nu_m}$ on
$\{\rho_m<\infty\}$, $0$ otherwise.

\begin{lemma}[Maximal inequality with marks]\label{BU:S-W-lem-ville}
Under (T9$^+$), $P(\exists m:\Upsilon^\circ_m\ge c)\le1/c$ for every $c>1$.
\end{lemma}
\begin{proof}
The proof of Lemma~\ref{BU:S-lem-ville} with $\mathcal G^\circ$, $\mathcal H^\circ$, $\mathsf A^\circ$, $Q^\circ$,
$\Upsilon^\circ$ in place of $\mathcal G$, $\mathcal H$, $\mathsf A$, $Q$, $\Upsilon$, Lemma~\ref{BU:S-W-lem-marks} in
place of Lemma~\ref{BU:lem-coins} and \eqref{BU:S-W-eq-coin} in place of $E[f_l\mid\mathcal G_{l-1}]\le1$. Two
paragraphs read differently. \emph{The coin:} on $\{\nu_m=l\}$ the variables $\Upsilon^\circ_0,\dots,\Upsilon^\circ_m$
are functions of $\mathsf A^\circ$, of $\tau_1,\dots,\tau_{l+1}$ and of the marks $\varsigma_1,\dots,\varsigma_l$ with
the kinds, indices and times of the completions $i\le l$, which are $\mathcal G^\circ_{i-1}$-measurable; so $W$ and
$\mathsf A^\circ_{\tau_{l+1}}Q^\circ_l\mathbf 1_W$ are $\mathcal G^\circ_l$-measurable, and
$E[\Upsilon^\circ_{m+1};W]\le E[\mathsf A^\circ_{\tau_{l+1}}Q^\circ_l;W]$ by \eqref{BU:S-W-eq-coin}.
\emph{Measurability:} the factors $f^\circ_i$ now read tool times too, which are data other than the epochs, so
$Y\mathbf 1\{\rho_m\le t\}$ is $\mathcal H^\circ_t$-measurable. ``Optional sampling'' and ``The arrivals'' are
unchanged.
\end{proof}

\begin{corollary}[The lower bound on the values]\label{BU:S-W-cor-low}
Assume a server of $\mathfrak S(1)$ and $y>0$; let $G^\circ_Z=\{\Upsilon^\circ_m<e^{\theta y}\ \forall m\}$, so
$P((G^\circ_Z)^c)\le e^{-\theta y}$. Almost surely on $G^\circ_Z$, for $n=n_0$ and for every $n=n_l$ with $\tau_l>t_0$,
if $n\le n_\zeta$ then, with $t^+_n=\max(t_n,t_0)$, $\Psi^\circ(X_n)>\Lambda_W+\gamma\,(t^+_n-t_0)-y$.
\end{corollary}
\begin{proof}
Such an $n$ is a point of the skeleton, so $\mathsf A^\circ_{t^+_n}Q^\circ_{l_n}<e^{\theta y}$. As in
Corollary~\ref{BU:S-cor-low} (Lemma~\ref{BU:S-lem-null}), $A^{\rm tr}_{n_0}=B+N(t_b,t_0]$ and
$A^{\rm tr}_n-A^{\rm tr}_{n_0}=N(t_0,t^+_n]$. By (W1) to (W3),
\begin{multline*}
\Psi^\circ(X_n)\ge v_1A^{\rm tr}_{n_0}+\psi_1(A^{\rm tr}_n-A^{\rm tr}_{n_0})-\theta^{-1}\log Q^\circ_{l_n}\\
-\kappa(1+\mu)\sum_{\tau_l\le t_0}\hat c_l-\kappa S^\circ_n,
\end{multline*}
and by (W4) the last two terms are at least
$-\kappa(1+\mu)(w-\sum\pi_q)-\kappa(t^+_n-t_0)-\kappa\sum\pi_q\ge-\kappa(1+\mu)w-\kappa(t^+_n-t_0)$. With
$-\theta^{-1}\log Q^\circ_{l_n}>-y+\theta^{-1}\log\mathsf A^\circ_{t^+_n}$, that is
$>-y-v_1N(t_b,t_0]-\psi_1N(t_0,t^+_n]+\lambda_vw+\lambda_\theta(t^+_n-t_0)$, the right side exceeds
$v_1B+(\lambda_v-\kappa(1+\mu))w+(\lambda_\theta-\kappa)(t^+_n-t_0)-y$.
\end{proof}
\noindent No depth event is used: a switch raises the value by construction, and the charge $\kappa(1+\mu)w$ for the
whole window takes the place of $\kappa P_s$ of Lemma~\ref{BU:S-lem-acc}.

\subsubsection{Theorem~\ref{BU:W-thm}: under (Ord) a follow-up sent after \texorpdfstring{$t_0$}{t0} stays outstanding}\label{BU:S-W-soj}
\begin{lemma}[Sojourn]\label{BU:S-W-lem-soj}
Assume (C), (T7) and (Ord). Let $\varrho$ be a tracked follow-up sent at an event of index $m$ with $n_0<m\le n_\zeta$,
at the time $S=t_m$. Then $\varrho$ is not completed at any time $\le S+W_1$.
\end{lemma}
\begin{proof}
$n_0\le m-1<n_\zeta$, so $\Phi(X_{m-1})>\poolM-x_1$. Let $\mathcal O$ be the set of the tracked requests outstanding in
$X_{m-1}$; all were sent before $\varrho$. Let $q_1$ be the first of them in $\prec$. By (Ord) every
$q\in\mathcal O\setminus\{q_1\}$ has received no service up to $S$ ($q_1$, sent before $q$, has not completed), and
$\varrho$ receives service only when all of $\mathcal O$ have completed. The total rate is at most one (T7), so
$\varrho$ starts no earlier than $S+\sum_{q\in\mathcal O\setminus\{q_1\}}\omega_q$, $\omega_q$ the work of $q$, and its
own work is positive. We bound the sum from below by $W_1$.

Let $\mathcal O_P$ be the set of the follow-ups in $\mathcal O$ sent at times $\le t_0$, and $n_P$ their number. The
other requests of $\mathcal O$ are first turns, of work $c^m_1=a'+b\,x_1$, or follow-ups sent at events of index in
$(n_0,m)$ that end tracked tool calls (not in $\mathcal C_0$), which miss by Theorem~\ref{BU:thm}(a) and have work
$a'+b\,x_k\ge b\,x_k$. Theorem~\ref{BU:thm}(a) makes each of them miss from the state at its send, and these sends
have indices below $m\le n_\zeta$, so these works hold whatever happens after the $n_\zeta$-th event. A request of $\mathcal O_P$ has
work at least $c_{\min}$. \emph{The contexts of $\mathcal O_P$.} If $w=0$, $\mathcal O_P$ is empty
(Lemma~\ref{BU:S-lem-depth}(c)). Let $w>0$. A request $(j,k)\in\mathcal O_P$ has $k\ge2$, and $j$ completed its turns
$1,\dots,k-1$ at times $\le t_0$; the sessions are distinct, and the tracked completions at times $\le t_0$ number at
most $\bar C_w$ (each received a work $\ge c_{\min}$ in $[t_b,t_0]$, (T7)). So $\sum_{\mathcal O_P}(k-1)\le \bar C_w$ and
$\sum_{\mathcal O_P}x_k\le x_1n_P+\num{GBMODG}\,\bar C_w$; also $\le x_Kn_P$; so the contexts of $\mathcal O_P$ sum to at
most $m_P(n_P)$.

If $q_1\notin\mathcal O_P$, the requests of $\mathcal O\setminus(\mathcal O_P\cup\{q_1\})$ have contexts that sum to more
than $\poolM-x_1-x_K-m_P(n_P)$, so $\sum_{\mathcal O\setminus\{q_1\}}\omega_q\ge c_{\min}n_P+b\,(\poolM-x_1-x_K-
m_P(n_P))^+$. If $q_1\in\mathcal O_P$ (so $n_P\ge1$), those of $\mathcal O\setminus\mathcal O_P$ have contexts that sum
to more than $\poolM-x_1-m_P(n_P)$, so the sum is at least $c_{\min}(n_P-1)+b\,(\poolM-x_1-m_P(n_P))^+$. Both are at
least $W_1$. (The proof of Theorem~\ref{BU:W-thm} uses the lemma only at the time $\zeta$.)
\end{proof}
\noindent At $w=\num{BUW60}$\,s, $\bar C_w=\lfloor\num{BUW60}/c_{\min}\rfloor$ and the least of the two minima defining $W_1$
is that of the first family at $n=4$; $W_1\ge\num{BUWTWONE}$\,s ($\num{BUWTWONEI}$\,s at $w=0$).

\subsubsection{Theorem~\ref{BU:W-thm}: tool calls with slack}\label{BU:S-W-tool}
A tracked tool call $c=(j,k)$, $k<K$, starts at the completion of $(j,k)$, at the event $n_c$ and time $L_c$, when $j$
continues, and ends at $\Gamma_c=L_c+Z_c$. Its \emph{weight} $g_c$ is the value of $j$ during the tool call:
$\phi_{k+1}$ if the completion is a window completion or a P-completion, $\psi_{k+1}$ if it is late. Its \emph{slack}
is $\sigma_c=x_{k+1}-\psi_{k+1}\ge0$. For $t_0\le\ell\le u\le u'$ let $\Xi^\circ(u,u';\ell)$ be the sum of $g_c$ over
the tracked tool calls with $n_c\le n_\zeta$, $L_c\le u'$ and $\Gamma_c\ge u$, minus the sum of $\sigma_c$ over those
with $n_c\le n_\zeta$, $L_c\le u'$ and $\ell<\Gamma_c<u$.

\begin{lemma}[Tool calls with slack]\label{BU:S-W-lem-tool}
Assume (C), (R), (T7) and (P$_\kappa$) with $\kappa_s=1$. For $\vartheta>0$, $t_0\le\ell\le u$ and $u'=u+h$,
$E[e^{\vartheta\,\Xi^\circ(u,u';\ell)}]\le\exp\{C^\circ(\vartheta,u-\ell)\}$.
\end{lemma}
\begin{proof}
Write $d=u-\ell$.

\emph{Step 0 (separation).} Let $L<L'$ be the times of two consecutive tracked completions. Just before $L$ the request
completed at $L$ has received a positive amount of service and is not completed; by (P$_\kappa$) with $\kappa_s=1$ no
other request sent at or after $t_b$ has received service then, and received service is continuous in time. So the
request completed at $L'$ received its whole work in $(L,L']$, and by (T7) $L'-L$ is at least its work. Two tracked
completions at the same time are excluded in the same way.

\emph{Step 1 (one tool call).} For a tool call that starts at $v\le u'$ with weight $g$ and slack $\sigma$, and $Z$ of
law $\mathrm{Exp}(\bar z)$, the events $\{Z\ge u-v\}$ and $\{\ell-v<Z<u-v\}$ are disjoint, and
$E\exp\{\vartheta g\mathbf 1\{Z\ge u-v\}-\vartheta\sigma\mathbf 1\{\ell-v<Z<u-v\}\}=1+\alpha(v)$ with
\begin{multline*}
\alpha(v)=(e^{\vartheta g}-1)P(Z\ge u-v)\\
-(1-e^{-\vartheta\sigma})P(\ell-v<Z<u-v)>-1 .
\end{multline*}
With $r=u-v$: for $r\le0$, $\alpha=e^{\vartheta g}-1$; for $r>0$, $P(Z\ge r)=e^{-r/\bar z}$ and
$P(r-d<Z<r)=e^{-(r-d)^+/\bar z}-e^{-r/\bar z}$. So $\alpha(v)\le A_{\tau,d}(u-v)$ for a type $\tau$ with $g_\tau=g$ and
$\sigma_\tau=\sigma$ \eqref{BU:W-eq-A}. For $0<r\le d$ the bracket of \eqref{BU:W-eq-A} is
$(e^{\vartheta g}-e^{-\vartheta\sigma})e^{-r/\bar z}-(1-e^{-\vartheta\sigma})$, decreasing in $r$; for $r>d$ it is
$e^{-r/\bar z}[e^{\vartheta g}-e^{-\vartheta\sigma}-(1-e^{-\vartheta\sigma})e^{d/\bar z}]$, decreasing if the constant
is positive and negative otherwise; it is continuous at $r=d$ and at most $e^{\vartheta g}-1$. Hence
$r\mapsto A_{\tau,d}(r)$ is non-increasing on $\mathbb R$, and it is non-decreasing in $g_\tau$.

\emph{Step 2 (every locally finite path).} We show
\begin{equation}\label{BU:S-W-eq-path}
\Sigma^\circ:=\sum_{c:\,n_c\le n_\zeta,\,L_c\le u'}A_{\tau_c,d}(u-L_c)\le C^\circ(\vartheta,d),
\end{equation}
the sum over the tracked tool calls, where $\tau_c\in\mathcal T$ is a type with $g_c\le g_{\tau_c}$,
$\sigma_c=\sigma_{\tau_c}$ and the work of the completed request at least $\omega_{\tau_c}$: a late completion of turn
$k$ at an event of index $\le n_\zeta$ has work $c^m_k$ (a first turn, or a miss by Theorem~\ref{BU:thm}(a)) and weight
$\psi_{k+1}$: the late type $k$; a window completion of turn~1 has work $c^m_1$ and weight $\phi_2\le\psi_2$: the late
type~1; a window completion or a P-completion of turn $k\ge2$ has work at least $c_{\min}$ and weight $\phi_{k+1}$: the
early type $k$ (these exist only if $w>0$, Lemma~\ref{BU:S-lem-depth}(c)). Fix such a $c$, with $\tau=\tau_c$, and let
$I_c=(L_c-\omega_\tau,L_c]$. By Step~0 the intervals $I_c$ are pairwise disjoint (each lies after the previous tracked
completion), and they lie in $(-\infty,u']$. For $t\in I_c$, $\min(t+\omega_\tau,u')\ge L_c$, and
$A_{\tau,d}(u-\cdot)$ is non-decreasing, so
\begin{multline*}
A_{\tau,d}(u-L_c)\le\frac1{\omega_\tau}\int_{I_c}A_{\tau,d}\big(u-\min(t+\omega_\tau,u')\big)\,dt\\
\le\int_{I_c}\max_{\tau'\in\mathcal T}\frac{A_{\tau',d}\big(u-\min(t+\omega_{\tau'},u')\big)}{\omega_{\tau'}}\,dt .
\end{multline*}
Sum over $c$ and substitute $s=u'-t$: then $u-\min(t+\omega,u')=(s-\omega)^+-h$, and
$A_{\tau,d}((s-\omega)^+-h)=A_{\tau,d}(s-h-\omega)$ because $A_{\tau,d}$ is constant on $(-\infty,0]$; this gives
\eqref{BU:S-W-eq-path}.

\emph{Step 3 (the martingale).} If the $n$-th event is the completion of a tracked $(j,k)$ and $j$ continues, let
$c_n=(j,k)$; put $\mathbf 1_n=\mathbf 1\{c_n\text{ defined},\ n\le n_\zeta,\ t_n\le u'\}$,
$I_n=\mathbf 1_n\mathbf 1\{Z_{c_n}\ge u-t_n\}$, $I'_n=\mathbf 1_n\mathbf 1\{\ell-t_n<Z_{c_n}<u-t_n\}$,
$\alpha_n=\mathbf 1_n\alpha_{c_n}(t_n)$ (the $\alpha$ of Step~1 with the weight $g_n$ and slack $\sigma_n$ of $c_n$) and
$D^\circ_n=\prod_{m\le n}e^{\vartheta(g_mI_m-\sigma_mI'_m)}/(1+\alpha_m)$. Then
$D^\circ_n-D^\circ_{n-1}=D^\circ_{n-1}\big(e^{\vartheta(g_nI_n-\sigma_nI'_n)}-1-\alpha_n\big)/(1+\alpha_n)$, where
$D^\circ_{n-1}/(1+\alpha_n)$ is bounded ($1+\alpha\ge e^{-\vartheta\sigma}$), and $E[D^\circ_n]=E[D^\circ_{n-1}]$: for
each tracked tool call $c$, on $\{c_n=c\}$ the first $n$ events, hence $t_n$, $\mathbf 1_n$, the weight, the slack and
$D^\circ_{n-1}$ (which reads the tool times $Z_{c_m}$, $c_m\ne c$), are functions of the data other than $Z_c$ (the
argument ($\alpha$), ($\beta$) of Sec.~\ref{BU:S-tool}, with the process in which $Z_c$ is replaced by $+\infty$),
$Z_c$ is independent of them with the law $\mathrm{Exp}(\bar z)$, and by Step~1 the conditional expectation of
$e^{\vartheta(gI-\sigma I')}$ is $1+\alpha$. So $E[D^\circ_n]=1$. On locally finite paths the two sums of $\Xi^\circ$
have finitely many terms, $\Xi^\circ=\lim_n\sum_{m\le n}(g_mI_m-\sigma_mI'_m)$, and
$e^{\vartheta\sum_{m\le n}(g_mI_m-\sigma_mI'_m)}=D^\circ_n\prod_{m\le n}(1+\alpha_m)\le D^\circ_ne^{\Sigma^\circ}\le
D^\circ_ne^{C^\circ(\vartheta,d)}$, by $1+\alpha\le e^\alpha\le e^A$ and \eqref{BU:S-W-eq-path}. Fatou's lemma gives the
claim.
\end{proof}
\noindent For $d=0$ the second term of \eqref{BU:W-eq-A} vanishes, $A_{\tau,0}(r)=(e^{\vartheta g_\tau}-1)e^{-r^+/\bar
z}$, and for a single type $C^\circ(\vartheta,0)=\frac{e^{\vartheta g}-1}{\omega}(\bar z+h)+(e^{\vartheta g}-1)$: the
constant of Lemma~\ref{BU:lem-tool} with $\beta_s$ replaced by the weight term of that type.

\subsubsection{Proof of Theorem~\ref{BU:W-thm}}\label{BU:S-W-proof}
Fix the parameters. For $i\ge0$ let $u_i=t_0+ih$, $u'_i=u_i+h$, $m_i=m_W+\gamma ih$; in case (B) let
$\ell_i=\max(u'_i-W_1,t_0)$, so that $u_i-\ell_i=\min(W_1-h,ih)=d_i$ (and $\ell_i\le u_i$ as $h<W_1$); in case (A) let
$\ell_i=u_i$ ($d_i=0$; the second sum of $\Xi^\circ$ is empty). Let $\Xi^\circ_i=\Xi^\circ(u_i,u'_i;\ell_i)$ and
$G^\circ_T=\{\Xi^\circ_i\le m_i\ \forall i\}$. By Markov's inequality with the exponent $\vartheta_i$ in the block $i$
and Lemma~\ref{BU:S-W-lem-tool}, $P((G^\circ_T)^c)\le\sum_i\exp\{C^\circ(\vartheta_i,d_i)-\vartheta_im_i\}$, and
$P((G^\circ_Z)^c)\le e^{-\theta y}$ (Corollary~\ref{BU:S-W-cor-low}). We show that $\zeta=\infty$ almost surely on
$G^\circ_Z\cap G^\circ_T$.

Suppose $\zeta<\infty$ and let $n=n_\zeta$. As in the proof of Theorem~\ref{BU:thm}(b), $n=n_0$ or $n=n_l$ with
$\tau_l>t_0$, so by Corollary~\ref{BU:S-W-cor-low}, with $s=\zeta-t_0$, $\Psi^\circ(X_n)>\Lambda_W+\gamma s-y$. Let
$i=\lfloor s/h\rfloor$, so $u_i\le\zeta\le u'_i$.

\emph{The sessions in tool calls.} A tracked session in a tool call $c$ in $X_n$ has $n_c\le n_\zeta$,
$L_c\le\zeta\le u'_i$ and $\Gamma_c\ge\zeta\ge u_i$, and its value in $X_n$ is $g_c$ (a tool call started at a window
completion or a P-completion belongs to an early session until its end). So $\Theta^\circ(X_n)$ is at most the first
sum of $\Xi^\circ_i$.

\emph{The slack (case (B)).} Let $c=(j,k)$ be a tracked tool call with $n_c\le n_\zeta$ and $\ell_i<\Gamma_c<u_i$. Its
end is the send of $\varrho=(j,k+1)$ at the time $S=\Gamma_c$, with $t_0\le\ell_i<S<u_i\le\zeta$, hence at an event of
index in $(n_0,n_\zeta)$. By Lemma~\ref{BU:S-W-lem-soj}, $\varrho$ is not completed by the time $S+W_1>u'_i\ge\zeta$, so
it is outstanding in $X_n$. The session $j$ has sent a request after $t_0$, so it is late, with value $\psi_{k+1}$,
while it adds $x_{k+1}=\psi_{k+1}+\sigma_c$ to $\Phi(X_n)$. Distinct such tool calls belong to distinct sessions (a
session has one outstanding request). Every other tracked session with an outstanding request adds to $\Phi(X_n)$ at
least its value ($\psi_k\le x_k$, $P_k\le x_k$), and a session in a tool call adds $0$. Hence
\begin{multline*}
\Phi(X_n)\ge\Psi^\circ(X_n)-\Theta^\circ(X_n)\\
+\sum\{\sigma_c:n_c\le n_\zeta,\ \ell_i<\Gamma_c<u_i\}\\
\ge\Psi^\circ(X_n)-\Xi^\circ_i.
\end{multline*}
In case (A) the same holds with the empty slack sum.

On $G^\circ_T$, $\Xi^\circ_i\le m_W+\gamma ih\le m_W+\gamma s$ ($\gamma>0$), so
$\Phi(X_n)>\Lambda_W+\gamma s-y-m_W-\gamma s=\poolM-x_1$, against $\Phi(X_{n_\zeta})\le\poolM-x_1$. So $\zeta=\infty$
almost surely on $G^\circ_Z\cap G^\circ_T$. The conclusions on $\{\zeta=\infty\}$ are those of
Theorem~\ref{BU:thm}(a), which holds for every server. \qed

\subsubsection{The numbers of Theorem~\ref{BU:W-thm}}\label{BU:S-W-num}
\emph{How the bounds are computed.} $\psi$ is the backward recursion of App.~\ref{BU:sec} at the least $\kappa$ with
$\psi_1=x_1$, and $\phi=\psi_2$. The window functions are bounded on a grid of step $\delta$ with every rounding towards
a smaller $v_1$: $V_{k+1}$ is non-increasing, so $g=e^{-\theta V_{k+1}}$ is non-decreasing, the integral $I(u)$ of
\eqref{BU:W-eq-H} is non-decreasing and obeys $I(u+\delta)\le e^{-\delta/\bar z}I(u)+(1-e^{-\delta/\bar z})g(u+\delta)$,
$I(0)=0$; on a cell $[u_i,u_{i+1}]$, $e^{-\theta H_k}\le1-q+q[e^{-u_i/\bar z-\theta\phi_{k+1}}+\bar I(u_{i+1})]$, $\bar
I$ the bound of $I$; the infima of \eqref{BU:W-eq-V} and \eqref{BU:W-eq-v1} are bounded below through the running
maximum of these cell bounds. $C^\circ(\vartheta,d)$ is bounded above by the left Riemann sum of the non-increasing
integrand of \eqref{BU:W-eq-C} and a bound of the tail. The blocks $i$ with $ih<W_1-h$ are grouped, each group using
the $C^\circ(\vartheta,d)$ of its least $d$ ($C^\circ$ is non-increasing in $d$) and its own $\vartheta$; the blocks
beyond form a geometric series. The arithmetic is double precision with relative safety factors, not interval
arithmetic and not the decimal evaluation of Sec.~\ref{BU:S-num}. A second program, written from the formulas without
the first one's library, recomputed the bounds at $B=\num{BUB200}$ of part (A) and of part (B) within a minute. Every printed value is rounded down to three decimals (Table~\ref{BU:W-tab}).

\emph{The parameters of part (B), $w=\num{BUW60}$\,s, $B=\num{BUB200}$.} At $\num{BURATE135}\,\lref$:
$\theta=\num{BUWTTH135}\cdot10^{-5}$ per token, $\kappa\approx\num{BUWTKAP135}$, $\gamma\approx\num{BUWTGAM135}$\,tokens/s,
$\mu=\num{BUWTMU135}$, $\phi=\psi_2$, $v_1=\psi_1=\num{GBMODE1}$, $h=\num{BUWTH}$\,s, $y\approx\num{BUWTY135}$,
$\Lambda_W\approx\num{BUWTLAM135}$, $m_W\approx\num{BUWTMZ135}$. At $\num{BURATE165}\,\lref$:
$\theta=\num{BUWTTH165}\cdot10^{-5}$, $\kappa\approx\num{BUWTKAP165}$, $\gamma\approx\num{BUWTGAM165}$\,tokens/s,
$\mu=\num{BUWTMU165}$, $\phi=\psi_2$, $v_1=\psi_1$, $h=\num{BUWTH}$\,s, $y\approx\num{BUWTY165}$,
$\Lambda_W\approx\num{BUWTLAM165}$, $m_W\approx\num{BUWTMZ165}$. The bounds at $\num{BUWTB198}$, $\num{BUWTB202}$ and
$\num{BUWTB205}$ sessions of App.~\ref{BU:W-sec} keep these parameters.

%% file: sections/supp/tab_sharpen_bounds_v2.tex
\begin{table*}[t]
\caption{The bounds of Theorem~\ref{SH:thm-keep} (keep mode) in the calibrated model
(\clause{LIFE2CAL}), unit-rate processor sharing, from the stationary all-hit state; $\tau_1$ is the first
eviction of a live item, miss or blocked send, $P(\tau_1\le t)\le p+rt$ and $E[\tau_1]\ge(1-p)^2/(2r)$, with
$(p,r)=(p_{\mathsf W},r_{\mathsf W})$; rates per second,
times in seconds. Every keep-mode entry is proved (Proposition~\ref{SH:prop-num}; resting on the product form, proved in App.~\ref{PF:sec}):
$p$ and $r$ are rounded up, lower bounds down, upper bounds up. ``Thm.~\ref{D:LT-ThmL2}'': its
stationary-start bound on the first miss (text's method, then the lattice value, which
is computed, not proved), for comparison. ``$Y$ alone'': $(1-P(A^0>\poolM))^2/(2r_{\mathsf O})$, a bound
on the all-hit network not printed in this version, not on the cached system. From the empty state
each mean bound is multiplied by $\pi(\varnothing)/(1-p)^2$, with $\pi(\varnothing)\ge$ $7.6{\times}10^{-4}$, $1.4{\times}10^{-4}$, $2.0{\times}10^{-5}$, $1.0{\times}10^{-6}$ at the four rates.
No entry is an engine statement.}\label{SH:tab}
\centering\footnotesize\setlength{\tabcolsep}{3.5pt}
\begin{tabular}{@{}rr|rrrrr|lr@{}}
\toprule
 & & & & & \multicolumn{2}{c|}{$P(\tau_1\le t)\le$} & & \\
pool & $\lambda/\lref$ & $p\le$ & $r\le$ & $E[\tau_1]\ge$ & $t=8{,}700$ & $t=28{,}800$ & Thm.~\ref{D:LT-ThmL2} & $Y$ alone\\
\midrule
300{,}000 & 1.35 & $8.76{\times}10^{-5}$ & $9.38{\times}10^{-6}$ & 53{,}300 & 0.082 & 0.271 & 5{,}480 & $2.75{\times}10^{8}$\\
\addlinespace[1pt]
300{,}000 & 1.65 & $8.60{\times}10^{-4}$ & $8.09{\times}10^{-5}$ & 6{,}170 & 0.705 & 1 & 572 & $6.16{\times}10^{6}$\\
\addlinespace[1pt]
300{,}000 & 2 & $7.11{\times}10^{-3}$ & $5.48{\times}10^{-4}$ & 900 & 1 & 1 & 6.7; 80 & 121{,}000\\
\addlinespace[1pt]
300{,}000 & 2.5 & $7.34{\times}10^{-2}$ & $3.61{\times}10^{-3}$ & 118 & 1 & 1 & ---; 0.033 & 930\\
\addlinespace[1pt]
600{,}000 & 2 & $5.13{\times}10^{-8}$ & $5.27{\times}10^{-9}$ & $9.48{\times}10^{7}$ & $4.59{\times}10^{-5}$ & $1.52{\times}10^{-4}$ & $8.8{\times}10^{6}$; $9.59{\times}10^{6}$ & $2.77{\times}10^{10}$\\
\addlinespace[1pt]
600{,}000 & 2.5 & $6.97{\times}10^{-5}$ & $4.19{\times}10^{-6}$ & 119{,}000 & 0.037 & 0.121 & 3{,}120; 6{,}140 & $1.15{\times}10^{6}$\\
\addlinespace[1pt]
955{,}757 & 2 & $2.28{\times}10^{-14}$ & $2.35{\times}10^{-15}$ & $2.13{\times}10^{14}$ & $2.05{\times}10^{-11}$ & $6.76{\times}10^{-11}$ & --- & $6.26{\times}10^{16}$\\
\addlinespace[1pt]
955{,}757 & 2.5 & $1.50{\times}10^{-8}$ & $8.99{\times}10^{-10}$ & $5.56{\times}10^{8}$ & $7.83{\times}10^{-6}$ & $2.59{\times}10^{-5}$ & --- & $5.39{\times}10^{9}$\\
\bottomrule
\end{tabular}
\end{table*}

%% file: sections/lean/appRecover.tex
\providecommand{\rcvF}{\mathcal F}
\providecommand{\rcvG}{\mathcal G}
\providecommand{\rcvD}{\mathcal D}
\providecommand{\rcvVm}{\tilde V^m}
\providecommand{\rcvVp}{V_\psi}
\providecommand{\rcvsm}{\sigma^m}
\providecommand{\rcvout}{n_{\rm out}}
\providecommand{\rcvntool}{n_{\rm tool}}
\providecommand{\rcvIdle}{\mathrm{Idle}}
\providecommand{\rcvthit}{\tau_{\rm hit}}
\providecommand{\rcvtcert}{\tau^{\rm cert}}
\providecommand{\rcvzb}{\bar z}
\providecommand{\rcvone}{\mathbf 1}

\subsection{Post-cut recovery time to the first hit: upper bound, lower bound, and first-order law}\label{RCV:sec}

Every statement in this subsection concerns \modelK{} (Definition~\ref{A:modelK}) started at time $0$ (representing an arrival-rate cut) from an arbitrary finite state $X_0$ at post-cut arrival rate $\lambda=\rho\,\lmiss$ ($\rho<1$); none is an engine measurement.

\paragraph{Setting (R0).} Hypotheses (T1) to (T9) are those of App.~\ref{TM:sec-set}.
\begin{itemize}[itemsep=1pt]
\item (T1) with no burst session: Model K (Definition \ref{A:modelK}), keep mode, a finite initial state as that
definition allows, Poisson($\lambda$) fresh arrivals, the independence (P5).
\item (T2), that is (K): every tool time, initial residuals included, is i.i.d.\ $\mathrm{Exp}$ with mean $\rcvzb$.
\item (T3): sizes by turn index, $e_{j,k}=e_k$, $x_{j,k}=x_k$, $x_1\le\dots\le x_K$, $x_k\le e_k$; so $x_{\min}=x_1$.
\item (T5): $G_{k+1}/G_k=q$ for $1\le k<K$; $p=1-q\in(0,1)$.
\item (T8$^0$) \emph{The turn counts of the sessions present at the cut.} Each active initial session $j$ (waiting, running, or in a tool call) has a \emph{turn
index} $k_j\in\{1,\dots,K\}$: the turn of its waiting or running request, or, if it is in a tool call, the turn of
the request it sends when the tool call ends (then $k_j\ge2$). Its turn count $T_j$ has the law of $T$ given
$T\ge k_j$, that is $P(T_j\ge k)=q^{k-k_j}$ for $k_j\le k\le K$; the $T_j$ are independent of each other, of the
families of (P5) and of $U$. Any initial session $j$ already ended with an idle cached item in $X_0$ (item (IS) of Definition \ref{A:modelK}) has no pending turn index and completes no further turn; its turn count is fixed at $T_j=c_j$ (the number of turns it already completed before the cut, $0$ for an artificial cached item). (Definition \ref{A:modelK} has a deterministic initial state, which fixes the active $k_j$ and ended $c_j$, and
lists the initial turn counts among the turn counts of (P5), with any law; $\rcvF_0$ contains them. (T8$^0$) fixes this
law, as (T8) does for burst sessions. So the model of (R0) is an instance of Definition \ref{A:modelK}, and the lemmas cited for that definition apply as printed.) Hypothesis (T8$^0$) is assumed. The definition of Model~K lets the turn counts of the initial sessions have any law, and that the state reached by a run before the cut has this law is not proved here.
\item The server obeys (C), (R$_{\rm loc}$), (I) and (Sat$^m$-1) with a constant $\mu_1>0$ (App.\ \ref{A:sub-A1}):
$\rcvsm(t)\ge\mu_1$ at every $t$ at which some request runs. \emph{The constant $c_{\min}$} is the one printed in (C):
there $0<c^h_k\le c^m_k$ for every $k$, and $c_{\min}=\min_kc^h_k>0$; so every admitted request, hit or miss, has
work at least $c_{\min}$.
\item (T9$^0$) \emph{Turn-count blindness for every session:} hypothesis (T9), asked for every initial and every
fresh session and read as a property of the server's rule on every history, as (T9$^+$) of App.\ \ref{BU:sec}: for
every $n$, the candidate event and the rates fixed after the $n$-th event, as functions of $(\mathcal E_n,U)$, do not
change when the turn count $T_j$ of a session $j$ that has arrived is replaced by any $T'_j$ with
$\min(T'_j,c_j+1)=\min(T_j,c_j+1)$, where $c_j$ is the number of turns of $j$ completed so far, the $k_j-1$ turns
completed before the cut included (for an initial session already ended in $X_0$, $c_j=T_j$, so $T'_j=T_j$ under every admissible replacement).
\item $\lambda=\rho\,\lmiss$ with $\rho>0$, $\lmiss=1/W_m$, $W_m=\sum_kG_kc^m_k$. (At $\rho=0$ the constant
$1/(\lambda p_0)$ below is infinite and the results say nothing.)
\end{itemize}
\emph{``At the cut''.} The initial state is the event state $X_0$ (event $0$ of item 9 of Definition
\ref{A:modelK}). Events can occur at time $0$ (an admission; the completion of a running request of the initial state
that owes no work), so $X(0)$, the state after all events at time $0$, can differ from $X_0$. Every quantity below
with the argument $(0)$, namely $\rcvVm(0)$, $\rcvVp(0)$, $\rcvntool(0)$, $n_K(0)$, $D_0$, and $\rcvout(0)$ in the definitions of $\iota_0$
and $I_0$, is read in $X_0$. Almost surely no Poisson arrival or tool-call completion occurs at time $0$ (Lemma~\ref{RCV:lem-null}\,(a)), and any completion at time $0$ of a running initial request that owes no work changes neither $\rcvVm$ nor admission order before $\rcvVm$ is evaluated (as in Lemma~\ref{RCV:lem-wb}), so $\rcvVm(X(0))=\rcvVm(X_0)=\rcvVm(0)$ almost surely; hence Lemma~\ref{RCV:lem-wb} at $s=0$ enters the proofs below with $\rcvVm(0)$ evaluated in $X_0$.

\paragraph{Two further hypotheses, used by the lower bound and by Theorem~\ref{RCV:thm-R2} only.}
(U1) \emph{Unit rate:} (Sat$^m$-1) holds with $\mu_1=1$ and (Hi) holds with $\mu_{\rm hi}=1$ ($\sigma(t)\le1$ at
every $t$). (P$^0_\kappa$) \emph{At most $\kappa_s$ partly served:} on every path, in the initial state $X_0$ and in
$X(u)$ for every $u\ge0$, at most $\kappa_s$ requests have received a positive amount of service and are not
completed. (A running request of the initial state with work $w$ that owes $\omega$ has received $w-\omega$; so one
that owes less than its work, in particular one that owes $0$, is partly served in $X_0$.)

\paragraph{Members.} (i) \emph{The serial server} of Proposition \ref{BU:prop-class}\,(ii): unit rate to the running
request admitted first, greedy FCFS admission. It obeys (C), (R) with bounded rates (hence (R$_{\rm loc}$)) and reads
no turn count on any history (that proposition; its argument does not use where a session came from, so it gives
(T9$^0$)). (I): if no request runs, the head fits ($e_k\le E_{\max}\le M$) and greedy admission admits it at once.
(U1): $\sigma=1$ whenever a request runs, and $\rcvsm\ge\sigma$. (P$^0_\kappa$) holds with $\kappa_s=\max(1,\kappa_0)$,
$\kappa_0$ the number of requests partly served in the initial state: a request with no service starts to be served
only when every request admitted before it has completed, so the number of partly served requests never rises above
$\max(1,\kappa_0)$. (ii) \emph{Unit-rate processor sharing with greedy FCFS admission}: (C), (R), bounded rates, (I)
and (U1) as for (i); (T9$^0$) as in (T9) of App.\ \ref{TM:sec-set}; (P$^0_\kappa$) with
$\kappa_s=\lfloor M/e_{\min}\rfloor$ (Proposition \ref{BU:prop-class}\,(i): a partly served request runs).

\paragraph{Quantities.} $\rcvout(u)$, $\rcvntool(u)$, $n(u)$ are the numbers of outstanding requests, of sessions in tool
calls and of sessions present in $X(u)$. $\rcvVm(u)$ and $A^m(a,a']$ are the miss-valued remaining work and the
miss-valued arriving work of App.\ \ref{A:sub-A5}; $\rcvsm$ and $\sigma$ are the miss-valued and the total rate.
\begin{itemize}[itemsep=1pt]
\item $\psi_{K+1}=0$ and $\psi_k=c^m_k+q\,\psi_{k+1}$ for $k=K,\dots,1$: under (T5),
$\psi_k=E[\sum_{i=k}^Tc^m_i\mid T\ge k]$ and $\psi_1=W_m$. $\psi^+=\max_{2\le k\le K}\psi_k$.
\item For an event state $x$: $\rcvVp(x)$ is the sum over the sessions present of $\psi_k$ for a waiting request of turn
$k$ and for a session in a tool call whose next turn is $k$, and of $c^m_k\,\omega/w+q\,\psi_{k+1}$ for a running
request of turn $k$ with work $w$ and owed work $\omega$. $\rcvVp(0)$ is its value in the initial state; by (T8$^0$),
$\rcvVp(0)=E[\rcvVm(0)]$.
\item $\rcvthit$ is the time of the first admission with a hit of a follow-up \emph{of the process}: a follow-up
$(i,k+1)$ whose previous turn $(i,k)$ completes at an event of the process (so the follow-ups that wait or run in the
initial state, or end a tool call in progress at time $0$, are not counted; these are the follow-ups in the scope of
Lemma \ref{A:ST-A1}). $\inf\emptyset=\infty$.
\item $\rcvIdle(a,b)=|\{u\in[a,b):\rcvout(u)=0\}|$. $\tau_1=\inf\{t\ge0:\rcvout(t)=0\}$.
\item $\iota_1=\rcvzb/(1+\lambda\rcvzb)$; $\iota_0=1/(\lambda+\rcvntool(0)/\rcvzb)$ if $\rcvout(0)=0$ and $\iota_0=0$ otherwise;
$p_0=q\,e^{-\lambda c^m_1/\mu_1}/(1+\lambda\rcvzb)$; $\varepsilon_K=\lambda\,q^{K-1}\iota_1$;
$n_K(0)=\sum_jq^{K-k_j}$ over the initial sessions present; and
\begin{align*}
C' &= \iota_0+\rcvzb+\frac1{\lambda p_0}+\frac pq\,(\rcvzb+\iota_1),\\
C_{\rm idle} &= C'+\iota_1\,n_K(0).
\end{align*}
By (T8$^0$), $n_K(0)$ is the mean number of the sessions present at the cut whose turn count is $K$. \emph{It is a
quantity of the state at the cut, not a constant:} $n_K(0)\le n(0)$, with equality when every session present is at
turn $K$, and $C_{\rm idle}$ is not bounded over the states at the cut (Sec.~\ref{RCV:sec-num}).
\item \emph{The certificate.} $t_n$ is the time of the $n$-th event and $X_n$ the event state after it ($X_0$ the
initial state). $\nu^{\rm cert}$ is the least $n\ge0$ such that the items $x_{k(q)}$ of the requests outstanding in
$X_n$ sum to at most $M-x_1$, and $\rcvtcert=t_{\nu^{\rm cert}}$.
\item $Kn$ denotes the maximum of $\sum_i\psi_{k_i}$ over all finite multisets $(k_i)$ of turn indices satisfying $\sum_ix_{k_i}\le M-x_1$.
\item $D_0=\sum_q(c^m_{k(q)}/c^h_{k(q)}-1)\,\omega_q(0)+\sum_j(c^m_{k_j}-c^h_{k_j})$, the first sum over the follow-ups
$q$ that run with a hit in the initial state, the second over the initial sessions $j$ with $k_j\ge2$ that wait or
are in a tool call in the initial state and whose item is in the pool in the initial state.
\item For $w>0$: $N_1(w)=\rcvntool(0)+w/c_{\min}+\kappa_s+e^{-w/\rcvzb}\big(\rcvVp(0)/((1-\rho)c_{\min})+\kappa_s\big)$.
\end{itemize}

\begin{theorem}[Upper bound]\label{RCV:thm-R}
Assume (R0) and $0<\rho<\mu_1(1-\varepsilon_K)$. Then
\begin{align*}
E[\rcvIdle(0,\rcvthit)] &\le C_{\rm idle}+\varepsilon_K\,E[\rcvthit],\\
E[\rcvthit] &\le \frac{\rcvVp(0)+\mu_1\,C_{\rm idle}}{\mu_1(1-\varepsilon_K)-\rho},
\end{align*}
and $P(\rcvthit>s)\le E[\rcvthit]/s$ for $s>0$. For $\mu_1=1$: $E[\rcvthit]\le(\rcvVp(0)+C_{\rm idle})/(1-\rho-\varepsilon_K)$.
\end{theorem}

\begin{proposition}[Lower bound]\label{RCV:prop-L}
Assume (R0), (U1), (P$^0_\kappa$) and $0<\rho<1$. Then $\rcvtcert\le\rcvthit$ on every locally finite path, and for every
$w>0$,
\begin{multline*}
(1-\rho)\,E[\rcvthit]\ \ge\ (1-\rho)\,E[\rcvtcert]\\
\ge\ \rcvVp(0)-D_0-Kn-\psi^+\,N_1(w).
\end{multline*}
\end{proposition}

\begin{theorem}[Upper bound, second form]\label{RCV:thm-R2}
Assume (R0), (U1), (P$^0_\kappa$) and $0<\rho<1-\varepsilon_K$. Then for every $w>0$,
\begin{multline*}
E[\rcvthit]\le\frac{\rcvVp(0)}{1-\rho}\\
+\frac{C'+\iota_1\,(1+N_1(w))+\varepsilon_K\,\psi^+N_1(w)/(1-\rho)}{1-\rho-\varepsilon_K}.
\end{multline*}
\end{theorem}

\begin{corollary}[The first-order law]\label{RCV:cor-B}
Under the hypotheses of Proposition~\ref{RCV:prop-L} and Theorem~\ref{RCV:thm-R2}, with
$w^*=\rcvzb\log\big(\rcvVp(0)/((1-\rho)\rcvzb)\big)$ when this is positive,
\[\frac{\rcvVp(0)-C_{\rm low}}{1-\rho}\le E[\rcvthit]\le\frac{\rcvVp(0)}{1-\rho}+C_2,\]
where $C_{\rm low}=D_0+Kn+\psi^+N_1(w^*)$ and $C_2$ is the second term of Theorem~\ref{RCV:thm-R2} at $w^*$. Here
$N_1(w^*)=\rcvntool(0)+\kappa_s(1+e^{-w^*/\rcvzb})+(\rcvzb/c_{\min})\big(1+\log(\rcvVp(0)/((1-\rho)\rcvzb))\big)$. Hence, for fixed
$\rho$, $\rcvzb$, $q$, $K$, costs, sizes, pool and $\kappa_s$, along any family of initial states with
$\rcvVp(0)\to\infty$, $\rcvntool(0)=o(\rcvVp(0))$, $D_0=o(\rcvVp(0))$ and $\iota_0$ bounded:
\begin{multline*}
E[\rcvthit]=\frac{\rcvVp(0)}{1-\rho}\,(1+o(1)),\\
\text{with an error }O\big(\rcvntool(0)+D_0+\log\rcvVp(0)\big).
\end{multline*}
\end{corollary}
\noindent Theorem~\ref{RCV:thm-R} is the smaller of the two upper bounds unless the depth is large (in the calibrated
model, from $\rcvVp(0)\approx49{,}000$\,s at $\rho=0.80$ and $15{,}300$\,s at $0.95$ on); Theorem~\ref{RCV:thm-R2} removes $\varepsilon_K$ from the leading term.

\subsubsection{Tools}\label{RCV:sec-tools}

Throughout, statements ``on every path'' are made on locally finite paths, a set of probability one (Lemma
\ref{A:LL-FactLF}). Hitting times of $u\mapsto X(u)$ and event times are stopping times of the completed filtration
$(\rcvF_t)$ of item 4 of Definition \ref{A:modelK}, and quantities read from the path up to a stopping time are
measurable for its $\sigma$-algebra (Remark \ref{A:G0}, item 1).

\begin{lemma}[Work balance]\label{RCV:lem-wb}
For every server obeying Definition \ref{A:modelK} with (C) and (R$_{\rm loc}$), on every locally finite path, for
$0\le s\le t<\infty$:
\begin{enumerate}[label=(\alph*),itemsep=1pt]
\item $\rcvVm(t)=\rcvVm(s)+A^m(s,t]-\int_s^t\rcvsm(u)\,du$.
\item $\int_s^t\rcvsm=\int_s^t\sigma+\Delta_{\rm hit}(s,t)$ with $\Delta_{\rm hit}(s,t)=\int_s^t(\rcvsm-\sigma)\ge0$, and
$\Delta_{\rm hit}(s,t)\le\sum_qd_q$, the sum over the follow-ups $q$ admitted with a hit that run at some instant of
$[s,t)$, where $d_q=(c^m_{k(q)}/c^h_{k(q)}-1)\,\omega_q(s)$ if $q$ runs in $X(s)$ and $d_q=c^m_{k(q)}-c^h_{k(q)}$
otherwise.
\item Under (I) and (Sat$^m$-1): $\mu_1\big(t-s-\rcvIdle(s,t)\big)\le\rcvVm(s)+A^m(s,t]-\rcvVm(t)$.
\item Under (Hi) with $\mu_{\rm hi}=1$: $\int_s^t\sigma\le t-s$.
\end{enumerate}
\end{lemma}
\begin{proof}
(a), (b) are direct pathwise accounting: For a request $q=(j,k)$ of a session arrived by $u$ let $v_q(u)=c^m_k$ if $q$ is not admitted in $X(u)$,
$c^m_k\omega_q(u)/w_q$ if it runs, and $0$ if it has completed; by the definition of App.\ \ref{A:sub-A5},
$\rcvVm(u)=\sum_qv_q(u)$, a finite sum. By (C), while $q$ runs $\omega_q$ decreases at rate $\sigma_q$ from $w_q$ at its
admission to $0$ at its completion; so $v_q$ is continuous, absolutely continuous, with derivative
$-\sigma_q(u)c^m_k/w_q\,\rcvone\{q\text{ runs at }u\}$ a.e. A session arriving at $\alpha\in(s,t]$ brings
$\sum_{k\le T_j}c^m_k$, its term of $A^m(s,t]$. Summing over the finitely many requests concerned and using
$\sum_{q\,\rm running}\sigma_qc^m_{k(q)}/w_q=\rcvsm$ gives (a). For (b): $\rcvsm-\sigma=\sum_{q\,\rm running}\sigma_q
(c^m_{k(q)}/w_q-1)$; a miss has $w_q=c^m_{k(q)}$ and contributes $0$, a hit contributes
$(c^m_k/c^h_k-1)\sigma_q\ge0$, and $\int_s^t\sigma_q\le\omega_q(s)$ if $q$ runs in $X(s)$ and $\le w_q=c^h_k$ always.
(c) At a time $u$ that carries no event and has $\rcvout(u)\ge1$, some request runs (Step 2 of the proof of Theorem
\ref{A:LL-Thm1}: (I), FCFS admission, local finiteness), so $\rcvsm(u)\ge\mu_1$; the event times in $[s,t]$ are
finitely many, so $\int_s^t\rcvsm\ge\mu_1|\{u\in[s,t):\rcvout(u)\ge1\}|=\mu_1(t-s-\rcvIdle(s,t))$; insert in (a). (For
$s=0$ and without the term $\rcvVm(t)$ this is Theorem \ref{A:LL-Thm1}\,(a) with $b=1$.) (d) is (Hi).
\end{proof}

\begin{lemma}[Wald]\label{RCV:lem-wald}
Assume (R0). Let $N_K(a,a']$ be the number of fresh sessions with $T=K$ arriving in $(a,a']$. For all
$(\rcvF_t)$-stopping times $\tau'\le\tau''$ with $E[\tau'']<\infty$:
$E[A^m(\tau',\tau'']]=\rho\,E[\tau''-\tau']$ and $E[N_K(\tau',\tau'']]=\lambda q^{K-1}E[\tau''-\tau']$.
\end{lemma}
\begin{proof}
By Lemma \ref{A:ST-A0p}\,(i) at a deterministic $s$, the fresh epochs after $s$ with their turn counts are independent
of $\rcvF_s$ and have the law of $\Pi$. So $A^m(0,t]-\rho t$ and $N_K(0,t]-\lambda q^{K-1}t$ (compound Poisson with
marks bounded by $W_{\max}$, minus their means; $\lambda E[W]=\rho$, $P(T=K)=q^{K-1}$) are right-continuous
$(\rcvF_t)$-martingales. Optional sampling at the bounded stopping times $\tau'\wedge n\le\tau''\wedge n$
(\textit{e.g.}\ Karatzas and Shreve, Ch.~1), then monotone convergence on both sides as $n\to\infty$.
\end{proof}

\begin{lemma}[An idle instant]\label{RCV:lem-idle}
Assume (R0). Let $\sigma$ be an $(\rcvF_t)$-stopping time and $E_\sigma=\{\sigma<\infty,\ \rcvout(\sigma)=0\}$. On
$E_\sigma$ let $m'=\rcvntool(\sigma)$, let $c_1,\dots,c_{m'}$ be the tool calls in progress at $\sigma$, and let $I$ be
the time from $\sigma$ to the next event. Then on $E_\sigma$: $I=\min(X,R_{c_1}(\sigma),\dots,R_{c_{m'}}(\sigma))$,
where $X$ is the first epoch of $\Pi_\sigma$; conditionally on $\rcvF_\sigma$ these $m'+1$ variables are independent,
$X\sim\mathrm{Exp}$ of rate $\lambda$ and each residual $\mathrm{Exp}$ of mean $\rcvzb$. Hence, on $E_\sigma$,
$E[I\mid\rcvF_\sigma]=1/(\lambda+m'/\rcvzb)$, and for an $\rcvF_\sigma$-measurable choice $c^*$ of one of these tool calls,
$P(\text{the next event after $\sigma$ is the end of }c^*\mid\rcvF_\sigma)=(1/\rcvzb)/(\lambda+m'/\rcvzb)$.
\end{lemma}
\begin{proof}
An admission needs a waiting request and a completion a running one; in a state with no outstanding request the
server has no candidate event, and there is no burst, so the next event is the earlier of the next fresh arrival and
the next end of a tool call in progress (item 9 of Definition \ref{A:modelK}). The conditional law is Lemma
\ref{D:T1-LemR} (stated under (K), (P5) for a server fixed by item 9), for the $\rcvF_\sigma$-measurable finite list of
the tool calls in progress at $\sigma$; a tool call that starts at $\sigma$ is in the list with its full length
((Q2) of App.\ \ref{TM:sec-set}). The two formulas are those of a minimum of independent exponentials.
\end{proof}

\paragraph{The coins.} We realize the turn counts as in App.\ \ref{BU:sec} (before Lemma \ref{BU:lem-coins}) and
App.~\ref{BU:S-coins}, with one change: every session is tracked. Give every active initial session and every fresh session $j$
(fresh sessions by their label), coins $(\xi_{j,k})_{k<K}$, i.i.d.\ Bernoulli($p$), and put
$T_j=\min(\{k:\ k_j\le k<K,\ \xi_{j,k}=1\}\cup\{K\})$, with $k_j=1$ for a fresh session; any initial session $j$ already ended with only an idle cached item in $X_0$ needs no coins and keeps its constant turn count $T_j=c_j$. Let $\rcvD$ be the
$\sigma$-algebra of the other driving data: the initial state (hence also the constant $T_j=c_j$ of already ended initial sessions), all Poisson epochs, the tool times $(Z_c)_{c\in
\mathcal C}$ and $U$ (by (T3) all size vectors are one fixed vector). The coins are independent of $\rcvD$ and of an
i.i.d.\ Bernoulli($p$) sequence $(\eta_l)$. This realizes the law of (R0): $T_j$ has the law of $T$ given $T\ge k_j$,
the fresh turn counts are i.i.d.\ and independent of the epochs, and all are independent of the rest. List the
completions that are events of the process in event order; the $l$-th is $(j_l,k_l)$, at the event of index $n_l$
and time $\tau_l$ ($n_l=\tau_l=\infty$ if there are fewer than $l$). Put $\xi_l=\xi_{j_l,k_l}$ if it exists and
$k_l<K$, and $\xi_l=\eta_l$ otherwise; $\rcvG_l=\sigma(\rcvD,\xi_1,\dots,\xi_l)$, completed. The session $j_l$ ends at its
$l$-th listed completion iff $k_l=K$ or $\xi_l=1$.

\begin{lemma}[Coins]\label{RCV:lem-coins}
Assume (R0). For every $l\ge1$:
\begin{enumerate}[label=(\roman*),itemsep=1pt]
\item $n_l$, $\tau_l$, $(j_l,k_l)$ and the first $n_l$ events of the path are $\rcvG_{l-1}$-measurable;
\item $P(\xi_l=1\mid\rcvG_{l-1})=p$ almost surely;
\item for every $l\ge0$, on $\{n_l<\infty\}$, conditionally on $\rcvG_l$ the coins at the positions $(j,k)$, $k<K$,
that are not among the first $l$ listed completions are i.i.d.\ Bernoulli($p$). In particular
$E[\rcvVm(X_{n_l})\rcvone_A]=E[\rcvVp(X_{n_l})\rcvone_A]$ for every $A\in\rcvG_l$ with $A\subseteq\{n_l<\infty\}$ ($n_0=0$).
\end{enumerate}
\end{lemma}
\begin{proof}
(i) and (ii) are the statement of Lemma \ref{BU:lem-coins}, whose proof (App.~\ref{BU:S-coins}: Lemma
\ref{BU:S-lem-agree} and Claims A and B) was written for the tracked sessions of that
appendix, the burst sessions and the fresh sessions after $t_b$. That proof uses four facts about the tracked
sessions, and each holds here for every session. (1) The coins are i.i.d.\ Bernoulli($p$) and independent of $\rcvD$ and
$(\eta_l)$: by the realization. (2) In the proof of Lemma \ref{BU:S-lem-agree}: if the first $n$ events agree on two
values of the driving data with the same $\rcvD$-part and the same coins at the completions among them, then
$\min(T_j,c_j+1)$ agrees for every session $j$ present or arrived. For a fresh session this is the argument there. For an
initial session already ended in $X_0$, $T_j=c_j$ is fixed in $\rcvD$ and agrees. For an
active initial session with no completion among the first $n$ events, $c_j=k_j-1$ and $T_j\ge k_j$ on every value, so
$\min(T_j,c_j+1)=k_j$; if completions of $j$ are among them, the last is $(j,c_j)$ with $c_j\ge k_j$, and $T_j=c_j$
iff $c_j=K$ or $\xi_{j,c_j}=1$, by the definition of $T_j$, a condition on an agreed coin. So in all cases
$\min(T_j,c_j+1)$ agrees, and it fixes whether $j$ is present and in which phase. (3) The server's rule is unchanged
under a replacement of $T_j$ that keeps $\min(T_j,c_j+1)$, on every history: this is (T9$^0$). (4) The path is a
measurable function of the driving data: Lemma \ref{A:T1-PathMeas}\,(a). With these four facts, Lemma~\ref{BU:S-lem-agree}, Claims A and B, and the proofs of (i) and (ii) in App.~\ref{BU:S-coins} apply directly with ``every session'' in place of ``tracked session''.

(iii) For a list $\pi=(\pi_1,\dots,\pi_l)$ of distinct positions let $\Omega_\pi$ be the event that at least $l$
completions occur and the first $l$ are those of $\pi$ in this order. By Claim B, $\Omega_\pi\in\sigma(\rcvD,\xi_{\pi_i}:
i<l)$. Let $A\in\rcvG_l$. As in the proof of (ii), up to a null set $A\cap\Omega_\pi=\Gamma\cap\Omega_\pi$ with
$\Gamma\in\sigma(\rcvD,\eta_i,\xi_{\pi_i}:i\le l)$ (on $\Omega_\pi$, $\xi_i$ is $\xi_{\pi_i}$ or $\eta_i$). The coins at
the positions outside $\pi$ are i.i.d.\ Bernoulli($p$) and independent of $\sigma(\rcvD,\eta,\xi_{\pi_i}:i\le l)$, which
contains $\Gamma\cap\Omega_\pi$; summing over the countably many $\pi$, which partition $\{n_l<\infty\}$, gives the
first claim. For the second: by (i) and Claim A (which give agreement of the first $n_l$ events and of the inter-event rates up to $\tau_l$), the event state $X_{n_l}$, including the owed works of running requests up to the fate of $j_l$, is
$\rcvG_{l-1}$-measurable, and the fate of $j_l$ is $\rcvG_l$-measurable; so the set of sessions present in $X_{n_l}$, their
phases, turn indices and owed works are $\rcvG_l$-measurable. A session present in $X_{n_l}$ with an outstanding
request of turn $k$ has $T_j=\min(\{i:k\le i<K,\xi_{j,i}=1\}\cup\{K\})$, and the positions $(j,i)$, $i\ge k$, are not
among the first $l$ completions; so given $\rcvG_l$ its turns after $k$ have mean miss-valued work
$\sum_{i>k}q^{i-k}c^m_i=q\psi_{k+1}$. A session in a tool call with next turn $k$ has the unused positions $(j,i)$,
$i\ge k$, and mean remaining work $\psi_k$. Summing, $E[\rcvVm(X_{n_l})\mid\rcvG_l]=\rcvVp(X_{n_l})$ on $\{n_l<\infty\}$. For
$l=0$ this is $E[\rcvVm(0)]=\rcvVp(0)$.
\end{proof}

\begin{lemma}[Sessions in tool calls at a stopping time]\label{RCV:lem-N}
Assume (R0), (Hi) with $\mu_{\rm hi}=1$ and (P$^0_\kappa$). For every $(\rcvF_t)$-stopping time $\tau$ with
$E[\tau]<\infty$ and every $w>0$:
\[E[\rcvntool(\tau)]\le\rcvntool(0)+\frac w{c_{\min}}+\kappa_s+e^{-w/\rcvzb}\Big(\frac{E[\tau]}{c_{\min}}+\kappa_s\Big).\]
\end{lemma}
\begin{proof}
$\mathcal C_0$ is the set of the tool calls in progress in the initial state $X_0$. Every other tool call $c$ starts
at a completion that is an event of the process, at a time $L_c\ge0$; distinct tool calls start at distinct
completions. $L_c=0$ is possible: a running request of $X_0$ that owes no work completes at an event of time $0$.

\emph{Counting completions.} (a) For $0\le s<s'$ the number of completions at times in $(s,s']$ is at most
$(s'-s)/c_{\min}+\kappa_s$: a request completed in $(s,s']$ either is partly served in $X(s)$ (at most $\kappa_s$ of
them, by (P$^0_\kappa$)) or has received no service by $s$, and then it receives its whole work, at least $c_{\min}$
((C)), in $(s,s']$, while the total service in $(s,s']$ is at most $s'-s$ ((Hi)). (b) For $s'\ge0$ the number of
completions at times in $[0,s']$, those at events of time $0$ included, is at most $s'/c_{\min}+\kappa_s$: a request
completed in $[0,s']$ either is partly served in $X_0$ (at most $\kappa_s$, by (P$^0_\kappa$) for $X_0$; a request
that completes at time $0$ is of this kind, because no service is given in an interval of length $0$) or has
received no service in $X_0$, and then it receives its whole work, at least $c_{\min}$, in $[0,s']$, while the total
service in $[0,s']$ is at most $s'$.

\emph{The tool calls in progress in $X(t)$, $t\ge0$.} (1) Those of $\mathcal C_0$: at most $\rcvntool(0)$. A tool call
$c\notin\mathcal C_0$ in progress in $X(t)$ has $0\le L_c\le t$ and ends after $t$: $Z_c>t-L_c$. (2) Those with
$L_c>t-w$. If $t>w$ they start at completions in $(t-w,t]$: at most $w/c_{\min}+\kappa_s$ by (a). If $t\le w$ they
start at completions in $[0,t]$: at most $t/c_{\min}+\kappa_s\le w/c_{\min}+\kappa_s$ by (b). (3) Those with
$L_c\le t-w$ (none if $t<w$): $Z_c>t-L_c\ge w$, so they are among the tool calls $c\notin\mathcal C_0$ with
$L_c\le t$ and $Z_c>w$. Hence
$\rcvntool(\tau)\le\rcvntool(0)+w/c_{\min}+\kappa_s+\sum_{c\notin\mathcal C_0}\rcvone\{L_c\le\tau,\ Z_c>w\}$.

\emph{The long ones.} Fix $c\notin\mathcal C_0$. $L_c$ is a stopping time, $\{L_c\le\tau\}\in\rcvF_{L_c}$, and $c$
starts at $L_c$ with its full length, so by Lemma \ref{D:T1-LemR} at the stopping time $L_c$ (index $c$, $u_1=w$,
$A=\{L_c\le\tau\}$): $P(L_c\le\tau,\ L_c<\infty,\ Z_c>w)=e^{-w/\rcvzb}P(L_c\le\tau,\ L_c<\infty)$. Summing over the
countably many $c$ (Tonelli): $E[\sum_c\rcvone\{L_c\le\tau,Z_c>w\}]=e^{-w/\rcvzb}E[\#\{c\notin\mathcal C_0:L_c\le\tau\}]
\le e^{-w/\rcvzb}(E[\tau]/c_{\min}+\kappa_s)$, since these tool calls start at distinct completions at times in
$[0,\tau]$, which number at most $\tau/c_{\min}+\kappa_s$ by (b).
\end{proof}

\begin{lemma}[No arrival and no end of a tool call at a completion time]\label{RCV:lem-null}
Assume (R0). Almost surely: (a) no Poisson epoch and no end of a tool call is at time $0$; (b) no Poisson epoch is
the time of a completion; (c) no end of a tool call is the time of a completion. Hence, almost surely: every event at
the time of a completion is a completion or an admission; if no request is outstanding in the event state $X_n$ just
after a completion at $t_n$, then $X(t_n)=X_n$; and if no request is outstanding in $X_0$, then $X(0)=X_0$.
\end{lemma}
\begin{proof}
(a) The epochs are almost surely positive. A tool call in progress in $X_0$ ends at its residual, and a tool call
that starts at an event of time $0$ ends at its length: countably many $\mathrm{Exp}$ variables of mean $\rcvzb$, almost
surely positive.

(b), (c). The argument is that of Lemma \ref{BU:S-lem-null} (App.~\ref{BU:S-null}), which is printed for the
Poisson epochs after a burst time under (C) and (T7). We write it out for both kinds of objects, with no burst
session, and with (R$_{\rm loc}$) in place of (T7). \emph{($\ast$)} By (C) and (R$_{\rm loc}$) the service received
by a request is $0$ at its admission, is not changed by an event, and between two events is the integral of its
rate, which is finite on bounded intervals; so it is a continuous function of time, the request completes when it
reaches the work, and the work is at least $c_{\min}>0$: a request does not complete at the time of its admission.

\emph{The object and the comparison process.} Either (b) the object is the $i$-th Poisson epoch
$V_i=V_{i-1}+\Delta V_i$ ($V_0=0$); then $Y$ is the process built by item 9 of Definition \ref{A:modelK}, with the same
rule, from the same data without the epochs $V_i,V_{i+1},\dots$, and we put $\beta=V_{i-1}$, $\zeta=\Delta V_i$. Or
(c) the object is the end $\Gamma_c=L_c+Z_c$ of a tool call $c$ ($L_c=0$ and $Z_c$ the residual if $c$ is in progress
in $X_0$), and $r>0$ is a rational number; then $Y$ is the process built with the same rule from the same data with
$Z_c$ replaced by the constant $r$ (the construction is defined for every value of the data by item 9 of Definition \ref{A:modelK}, and is locally finite for arbitrary arrival epochs and tool times by Lemma \ref{A:LL-FactLF}), $\beta$ is the time at
which $c$ starts in $Y$ ($\infty$ if it does not), and $\zeta=Z_c$. In both cases $Y$, hence $\beta$ and the
countable set $\mathcal T_Y$ of the event times of $Y$ (locally finite by Lemma \ref{A:LL-FactLF}), is a measurable function (by the construction map of Lemma \ref{A:T1-PathMeas}\,(a) evaluated on deterministic data slices, as in Lemma \ref{A:T1-PathMeas}\,(b)) of
data that are independent of $\zeta$ ((P5), (K)), and $\zeta$ has a density. So
$P(\beta<\infty,\ \beta+\zeta\in\mathcal T_Y)=0$.

\emph{Claim.} On a locally finite path, let $\theta>0$ be the time of the object ($\theta=V_i$; or $\theta=\Gamma_c$
for a tool call $c$ that starts in $X$, with $0<Z_c<r$). If a request $\varrho$ completes in $X$ at the time $\theta$,
then $\beta+\zeta=\theta$ and $\theta\in\mathcal T_Y$.

\emph{Step 1.} Let $n^*$ be the number of events of $X$ at times $<\theta$. The first $n^*$ events of $X$ and of $Y$
agree, with the same histories. Induction: after a common history $\mathcal E_n$ the objects that compete for the
next event are the candidate, a function of $(\mathcal E_n,U)$, the next arrival, and the ends of the tool calls in
progress, which are the same calls with the same starts. They are the same in $X$ and in $Y$ except for objects at
times $\ge\theta$: in (b) the epochs $V_i,V_{i+1},\dots$, which only $X$ has; in (c) the end of $c$, at $\theta$ in
$X$ and at $L_c+r>\theta$ in $Y$ (and the history does not contain $Z_c$ before the end of $c$: a tool time is
revealed at the send, item 9). For $n<n^*$ the next event of $X$ is at a time $<\theta$; it is the first of the
earliest common objects, so it is the next event of $Y$. In (c), $c$ starts at one of these events or is in progress
in $X_0$ (because $Z_c>0$ by hypothesis), so $\beta=L_c$; in both cases $\beta+\zeta=\theta$. Also, after $\mathcal E_{n^*}$ every
competing object of $X$ is at a time $\ge\theta$ (the next event of $X$ is at $\theta$), so every competing object of
$Y$ is, and every event of $Y$ after its $n^*$-th is at a time $\ge\theta$.

\emph{Step 2.} By ($\ast$), $\varrho$ was admitted at a time $<\theta$ or runs in $X_0$; so it runs in $X_{n^*}$, and since $X$ and $Y$ share the first $n^*$ events and inter-event rates, $\varrho$ also runs in $Y_{n^*}$ with the same owed work at $t_{n^*}$. On
$[t_{n^*},\theta)$ the rates of $X$ are those fixed after $\mathcal E_{n^*}$ ((R$_{\rm loc}$)), and the events at the time
$\theta$ that precede the completion of $\varrho$ do not change its received service; so under the rates fixed
after $\mathcal E_{n^*}$ the received service of $\varrho$ is below its work before $\theta$ and reaches it at
$\theta$. The same rates, determined by $(\mathcal E_{n^*},U)$ alone, are in force in $Y$ from $t_{n^*}$ to its next event. Hence the candidate event fixed after $\mathcal E_{n^*}$ is identical in $X$ and $Y$: its time cannot exceed $\theta$, or else $\varrho$ would reach its work in $Y$ before the next event without completing, against (C), which the rule obeys on every history; and by Step 1 every event of $Y$ after its $n^*$-th lies at a time $\ge\theta$. Thus $Y$'s $(n^*+1)$-th event occurs at $\theta$: $\theta\in\mathcal T_Y$. This proves the claim.

By the claim, the event of (b) for the epoch $i$ lies in $\{\theta=0\}\cup\{\beta+\zeta\in\mathcal T_Y\}$, a null set, and the event
of (c) for the tool call $c$ is contained in $\{Z_c=0\}\cup\{\theta=0\}\cup\bigcup_r\{\beta<\infty,\
\beta+\zeta\in\mathcal T_Y\}$ for $Y=Y^{(c,r)}$; there are countably many $i$, $c$ and rational $r>0$, and $P(Z_c=0)=P(\theta=0)=0$ by (a).

\emph{The consequences.} An event is an arrival, a send (the end of a tool call), an admission or a completion; by
(b) and (c) the first two do not occur at the time of a completion. In an event state with no outstanding request the
server has no candidate (an admission needs a waiting request, a completion a running one), so the next event is an
arrival or a send; after a completion at $t_n$ it is almost surely not at $t_n$, by (b) and (c), and after event $0$
it is almost surely not at time $0$, by (a).
\end{proof}

\subsubsection{Proof of Theorem~\ref{RCV:thm-R}}\label{RCV:sec-pfR}

\paragraph{Notation.} Call the $l$-th listed completion \emph{emptying}, $l\in\mathcal E$, if $n_l<\infty$ and no
request is outstanding in $X_{n_l}$ (equivalently, $(j_l,k_l)$ is the only outstanding request in $X_{n_l-1}$). For
$l\in\mathcal E$: $m_l$ is the number of sessions other than $j_l$ in tool calls in $X_{n_l}$; $I_l$ is the time from
$\tau_l$ to the next event; $\mathrm{cont}_l=\{k_l<T_{j_l}\}$ ($j_l$ goes to a tool call) and
$\mathrm{end}_l$ its complement; $\mathrm{succ}_l$ is the event that $\mathrm{cont}_l$ holds and the next event
after $n_l$ is the send of $(j_l,k_l+1)$. $H_l=1$ if no follow-up of the process is admitted with a hit at an event
of index $\le n_l$, and $H_l=0$ otherwise. Fix an integer $n$ and put $\tau_n=\rcvthit\wedge n$ and
$a_l=\rcvone\{l\in\mathcal E\}H_l\rcvone\{\tau_l<n\}$. If $\rcvout(0)=0$ let $I_0$ be the time of the first event; otherwise
$I_0=0$.

\paragraph{Step 1 (a success is a hit).} \emph{On $\mathrm{succ}_l$, $l\in\mathcal E$, the event after the send of
$r=(j_l,k_l+1)$ is its admission with a hit, at the time $\tau_l+I_l$; so $\rcvthit\le\tau_l+I_l$, and
$\sum_{l\in\mathcal E}H_l\rcvone_{\mathrm{succ}_l}\le1$.} After the send no request runs and $r$ waits, so by (I) it is
admitted at once. Apply Lemma \ref{A:ST-A1}\,(a) to $r$ ($i=j_l$, $L=\tau_l$, an event of the process). In that
lemma ``before $L$'' and ``sent before $S$'' are read in the order of the events (ties by the fixed strict order,
Realization of App.\ \ref{TM:sec-set}; the proof of Lemma \ref{A:ST-A1} works on the event interval $(L,A)$): here $L$
is the event of index $n_l$, and a request completed at an earlier event at the same time, which processor sharing
allows, is completed before $L$. A request of another session sent at an event of index $<n_l$ is completed at an
event of index $<n_l$, because no request is outstanding in $X_{n_l}$ and the completion at $n_l$ is of session $i$;
no request is sent between $L$ and the send of $r$, because that send is the next event. So $\mathcal R=\emptyset$,
$D^+=0$, and $D^++s_i=x_{k_l}\le e_{k_l}\le M$ ((H1), (H2)): $r$ hits. It is a follow-up of the process, admitted
at the event $n_l+2$; every later emptying completion $l'$ has $n_{l'}>n_l+2$, hence $H_{l'}=0$.

\paragraph{Step 2 (the idle set).} \emph{$\rcvIdle(0,\tau_n)\le I_0+\sum_la_lI_l$.} The number of outstanding
requests decreases only at completions. So a maximal interval of $\{u:\rcvout(u)=0\}$ starts at $0$ or at an emptying
completion $\tau_l$, and it ends at the next event, which is a send (in a state with no outstanding request the only
possible events are an arrival and the end of a tool call, and each sends a request). So $\{u:\rcvout(u)=0\}=[0,I_0)
\cup\bigcup_{l\in\mathcal E}[\tau_l,\tau_l+I_l)$. If $[\tau_l,\tau_l+I_l)$ meets $[0,\tau_n)$ then $\tau_l<n$ and
$\tau_l<\rcvthit$; an admission at an event of index $\le n_l$ has a time $\le\tau_l<\rcvthit$, so it is not a hit of a
follow-up of the process: $H_l=1$.

\paragraph{Step 3 (one idle period).} $\tau_l$ is a stopping time, and $\rcvone\{l\in\mathcal E\}$, $H_l$, $m_l$, $k_l$
and $\mathrm{cont}_l$ are $\rcvF_{\tau_l}$-measurable (the turn count of $j_l$ is revealed at its arrival). By
Lemma~\ref{RCV:lem-null}, almost surely on $\{l\in\mathcal E\}$ no event follows the $l$-th completion at the time
$\tau_l$: $X(\tau_l)=X_{n_l}$, so $\rcvout(\tau_l)=0$ (the event $E_{\tau_l}$ of Lemma~\ref{RCV:lem-idle} contains
$\{l\in\mathcal E\}$ up to a null set), and the tool calls in progress at $\tau_l$ are those of the $m_l$ other
sessions and, on $\mathrm{cont}_l$, the tool call $c^*=(j_l,k_l)$ that starts at $\tau_l$. Lemma~\ref{RCV:lem-idle} at
$\sigma=\tau_l$ gives, almost surely on $\{l\in\mathcal E\}$,
\begin{align}
\text{on }\mathrm{cont}_l:&\quad E[I_l\mid\rcvF_{\tau_l}]=\frac1{\lambda+(m_l+1)/\rcvzb}\nonumber\\
&=\rcvzb\,P(\mathrm{succ}_l\mid\rcvF_{\tau_l}),\nonumber\\
&\quad P(\mathrm{succ}_l\mid\rcvF_{\tau_l})=\frac1{1+\lambda\rcvzb+m_l};\label{RCV:eq-cont}\\
\text{on }\mathrm{end}_l:&\quad E[I_l\mid\rcvF_{\tau_l}]=\frac1{\lambda+m_l/\rcvzb}.\label{RCV:eq-end}
\end{align}
By \eqref{RCV:eq-cont} and Step 1,
\begin{multline}\label{RCV:eq-A}
\sum_lE[a_l\rcvone_{\mathrm{cont}_l}I_l]=\rcvzb\sum_lE[a_l\rcvone_{\mathrm{succ}_l}]\\
\le\rcvzb\,E\Big[\sum_{l\in\mathcal E}H_l\rcvone_{\mathrm{succ}_l}\Big]\le\rcvzb .
\end{multline}
Likewise $E[I_0]=\iota_0$: if no request is outstanding in $X_0$ then $X(0)=X_0$ almost surely
(Lemma~\ref{RCV:lem-null}) and Lemma~\ref{RCV:lem-idle} applies at $\sigma=0$; otherwise $I_0=0=\iota_0$.

\paragraph{Step 4 (the session ends and the system is empty).} \emph{$\sum_lE[a_l\rcvone_{\mathrm{end}_l}\rcvone\{m_l=0\}
I_l]\le1/(\lambda p_0)$.} By \eqref{RCV:eq-end} the left side is at most $\lambda^{-1}E[\mathcal N_0]$, where
$\mathcal N_0$ is the number of $l\in\mathcal E$ with $H_l=1$, $\mathrm{end}_l$ and $m_l=0$. Let $\theta_v$ be the
time of the $v$-th such $l$ ($\infty$ if there are fewer); the $\theta_v$ are stopping times, and at $\theta_v<
\infty$ no session is present (in $X_{n_l}$ by the definition of $\mathcal N_0$, and $X(\theta_v)=X_{n_l}$ almost
surely by Lemma~\ref{RCV:lem-null}). Let $X_1$ be the first epoch of $\Pi_{\theta_v}$, $T'$ its mark, $X_2$ the gap to
the second epoch, and $Z'$ the tool time of $c'=(N(\theta_v)+1,1)$, the first tool call of the next fresh session;
$c'$ is an $\rcvF_{\theta_v}$-measurable index of a tool call that has not started, so by Lemma \ref{D:T1-LemR}, given
$\rcvF_{\theta_v}$, $Z'\sim\mathrm{Exp}$ with mean $\rcvzb$ is independent of $\Pi_{\theta_v}$, which has the law of $\Pi$.
Let $E_v=\{\theta_v<\infty,\ T'\ge2,\ X_2>c^m_1/\mu_1+Z'\}$. Then
\begin{align*}
P(E_v\mid\rcvF_{\theta_v}) &= q\,E\big[e^{-\lambda(c^m_1/\mu_1+Z')}\big]\\
&= \frac{q\,e^{-\lambda c^m_1/\mu_1}}{1+\lambda\rcvzb}=p_0\quad\text{on }\{\theta_v<\infty\}.
\end{align*}
On $E_v$: the next session arrives at $\alpha=\theta_v+X_1$ into a system with no session present, its turn~1 is
admitted at once ((I)), it is the only running request and it misses, so $\rcvsm=\sigma_q\ge\mu_1$ and it completes at
some $L\le\alpha+c^m_1/\mu_1$, provided no other event occurs before; the only other possible events are arrivals,
and there is none before $\alpha+c^m_1/\mu_1+Z'$. This completion is emptying with $\mathrm{cont}$ ($T'\ge2$), and
the next event is the send of its turn~2 at $L+Z'$: a success. By Step 1 a follow-up of the process is admitted with
a hit at that time, and no emptying completion with $\mathrm{end}$ lies in between. So $\theta_{v+1}=\infty$ on $E_v$,
$P(\theta_{v+1}<\infty)\le(1-p_0)P(\theta_v<\infty)$, and $E[\mathcal N_0]=\sum_{v\ge1}P(\theta_v<\infty)\le1/p_0$.

\paragraph{Step 5 (the session ends at a turn $k<K$, others are in tool calls: the coin pays).} Let
$b_l=a_l\rcvone\{k_l<K,\ m_l\ge1\}/(\lambda+m_l/\rcvzb)$. All its factors are read from the first $n_l$ events, so $b_l$
is $\rcvG_{l-1}$-measurable (Lemma~\ref{RCV:lem-coins}\,(i)), and for $k_l<K$, $\mathrm{end}_l=\{\xi_l=1\}$ and
$\mathrm{cont}_l=\{\xi_l=0\}$. By Lemma~\ref{RCV:lem-coins}\,(ii), $E[b_l\rcvone\{\xi_l=1\}]=p\,E[b_l]$ and
$E[b_l\rcvone\{\xi_l=0\}]=q\,E[b_l]$, so
\[E[b_l\rcvone_{\mathrm{end}_l}]=\frac pq\,E[b_l\rcvone_{\mathrm{cont}_l}].\]
On $\mathrm{cont}_l$, by \eqref{RCV:eq-cont}, $1/(\lambda+m_l/\rcvzb)=\big(\rcvzb+1/(\lambda+m_l/\rcvzb)\big)P(\mathrm{succ}_l\mid
\rcvF_{\tau_l})$, because $(1+\lambda\rcvzb+m)/(\lambda+m/\rcvzb)=\rcvzb+1/(\lambda+m/\rcvzb)$; and $1/(\lambda+m/\rcvzb)\le\iota_1$
for $m\ge1$. The other factors of $b_l\rcvone_{\mathrm{cont}_l}$ are $\rcvF_{\tau_l}$-measurable, so $E[b_l
\rcvone_{\mathrm{cont}_l}]\le(\rcvzb+\iota_1)E[a_l\rcvone_{\mathrm{succ}_l}]$. With \eqref{RCV:eq-end} and Step 1,
\begin{align}\label{RCV:eq-B}
&\sum_lE[a_l\rcvone_{\mathrm{end}_l}\rcvone\{k_l<K,m_l\ge1\}I_l]=\sum_lE[b_l\rcvone_{\mathrm{end}_l}]\nonumber\\
&\quad\le\frac pq(\rcvzb+\iota_1)\sum_lE[a_l\rcvone_{\mathrm{succ}_l}]\le\frac pq(\rcvzb+\iota_1).
\end{align}

\paragraph{Step 6 (the session ends at turn $K$, others are in tool calls: a count).} By \eqref{RCV:eq-end},
$E[a_l\rcvone\{k_l=K,m_l\ge1\}I_l]\le\iota_1E[a_l\rcvone\{k_l=K\}]$. If $a_l\rcvone\{k_l=K\}=1$ then $j_l$ has $T=K$, and
$\tau_l\le\tau_n$ ($\tau_l<n$, and $H_l=1$ puts every hit of a follow-up of the process at an event of index
$>n_l$); so $j_l$ is an initial session with $T_j=K$ or a fresh session with $T=K$ and epoch in $(0,\tau_n]$, and
distinct $l$ have distinct sessions. By (T8$^0$) and Lemma~\ref{RCV:lem-wald},
\begin{align}\label{RCV:eq-C}
&\sum_lE[a_l\rcvone\{k_l=K,m_l\ge1\}I_l]\nonumber\\
&\quad\le \iota_1\Big(\sum_jq^{K-k_j}+\lambda q^{K-1}E[\tau_n]\Big)\nonumber\\
&\quad= \iota_1n_K(0)+\varepsilon_KE[\tau_n].
\end{align}

\paragraph{Step 7 (assembly).} Every $l\in\mathcal E$ is in exactly one of the cases of \eqref{RCV:eq-A}, Step 4,
\eqref{RCV:eq-B}, \eqref{RCV:eq-C}. With Step 2,
\begin{align}\label{RCV:eq-idle}
E[\rcvIdle(0,\tau_n)] &\le \iota_0+\rcvzb+\frac1{\lambda p_0}+\frac pq(\rcvzb+\iota_1)+\iota_1n_K(0)\nonumber\\
&\quad+\varepsilon_KE[\tau_n]=C_{\rm idle}+\varepsilon_KE[\tau_n].
\end{align}
Lemma~\ref{RCV:lem-wb}\,(c) at $s=0$, $t=\tau_n$ (using $\rcvVm(X(0))=\rcvVm(0)$ almost surely by Lemma~\ref{RCV:lem-null}\,(a)) gives $\mu_1(\tau_n-\rcvIdle(0,\tau_n))\le\rcvVm(0)+A^m(0,\tau_n]$. All terms
are integrable ($\tau_n\le n$); take expectations with $E[\rcvVm(0)]=\rcvVp(0)$ and Lemma~\ref{RCV:lem-wald}:
\[\mu_1E[\tau_n]\le\rcvVp(0)+\rho E[\tau_n]+\mu_1\big(C_{\rm idle}+\varepsilon_KE[\tau_n]\big),\]
that is $(\mu_1(1-\varepsilon_K)-\rho)E[\rcvthit\wedge n]\le\rcvVp(0)+\mu_1C_{\rm idle}$. Let $n\to\infty$ (monotone
convergence): the bound on $E[\rcvthit]$; then \eqref{RCV:eq-idle} and monotone convergence give the bound on
$E[\rcvIdle(0,\rcvthit)]$, and Markov's inequality the tail. \qed

\subsubsection{Proof of Proposition~\ref{RCV:prop-L}}\label{RCV:sec-pfL}

\emph{(L1) $\rcvtcert\le\tau_1$ and $E[\tau_1]\le\rcvVp(0)/(1-\rho)$.} When no request is outstanding the items sum to
$0\le M-x_1$, so the first such event state is a certificate state. By Lemma~\ref{RCV:lem-wb}\,(c) with $\mu_1=1$,
$s=0$, $t=\tau_1\wedge n$ and $\rcvIdle(0,\tau_1\wedge n)=0$ (with $\rcvVm(X(0))=\rcvVm(0)$ almost surely): $\tau_1\wedge n\le\rcvVm(0)+A^m(0,\tau_1\wedge n]$; take
expectations (Lemma~\ref{RCV:lem-wald}) and let $n\to\infty$.

\emph{(L2) A follow-up of the process sent at an event of index $m+1\le\nu^{\rm cert}$ misses; hence
$\rcvthit\ge\rcvtcert$.} Let $r=(i,k+1)$ be such a follow-up. Then $m<\nu^{\rm cert}$, so in $X_m$, the state just before
its send, the items of the outstanding requests sum to more than $M-x_1$. In $X_m$ session $i$ is in a tool call, so
these are requests of other sessions, and $s_i=x_k\ge x_1$: $\sum_{q\in\mathrm{Out}(S^-)}x_q+s_i>M$, and $r$
misses (Lemma \ref{A:ST-A2b} with $\underline x=x$, keep mode). So a follow-up of the process that hits is sent at an
event of index $>\nu^{\rm cert}$, at a time $\ge\rcvtcert$, and is admitted no earlier.

\emph{(L3) $\Delta_{\rm hit}(0,\rcvtcert)\le D_0$.} By Lemma~\ref{RCV:lem-wb}\,(b) only the follow-ups $q$ admitted with a
hit that run at some instant of $[0,\rcvtcert)$ contribute. (1) $q$ runs in the initial state: its term is the first
sum of $D_0$. (2) $q$ is a follow-up of the initial state admitted after time $0$ (it waits at $0$ or ends a tool
call in progress at $0$): it hits only if the item of its session is in the pool at its admission; an item enters
the pool only at the completion of a request of its own session (item 6 of Definition \ref{A:modelK}), and the
session completes none between time $0$ and that admission; so the item is in the pool in the initial state, and the
term $c^m_{k_j}-c^h_{k_j}$ is in the second sum of $D_0$. (3) $q$ is a follow-up of the process: it is admitted at a
time $<\rcvtcert=t_{\nu^{\rm cert}}$, so at an event of index $<\nu^{\rm cert}$, and sent earlier; by (L2) it misses.
So there is no third kind.

\emph{(L4) The balance.} By Lemma~\ref{RCV:lem-wb}\,(a), (b), (d) at $s=0$, $t=\rcvtcert$ (with $\rcvVm(X(0))=\rcvVm(0)$ almost surely) and (L3):
$\rcvVm(\rcvtcert)\ge\rcvVm(0)+A^m(0,\rcvtcert]-\rcvtcert-D_0$. By (L1) and Lemma~\ref{RCV:lem-wald} all terms are integrable and
\[(1-\rho)E[\rcvtcert]\ge\rcvVp(0)-D_0-E[\rcvVm(\rcvtcert)].\]

\emph{(L5) $E[\rcvVm(\rcvtcert)]\le Kn+\psi^+E[\rcvntool(\rcvtcert)]$.} The sum of the items of the outstanding requests
decreases only at completions, so $\nu^{\rm cert}$ is $0$ or the index $n_l$ of a listed completion; $\{\nu^{\rm
cert}=n_l\}$ is read from the first $n_l$ events, so it is in $\rcvG_{l-1}\subseteq\rcvG_l$ (Lemma~\ref{RCV:lem-coins}\,(i)).
By Lemma~\ref{RCV:lem-null}, almost surely the events at the time $\rcvtcert$ that follow the event $\nu^{\rm cert}$ are
completions and admissions only (for $\nu^{\rm cert}=0$: no arrival and no end of a tool call is at time $0$, and
then (b), (c) if a completion occurs at time $0$). Neither changes $\rcvVm$: in the sum $\rcvVm=\sum_qv_q$ of the proof
of Lemma~\ref{RCV:lem-wb} only an arrival adds terms, an admission leaves $v_q=c^m_k$, and a request that completes
has $v_q=0$ just before. And neither lowers the number of sessions in tool calls. So, almost surely,
$\rcvVm(\rcvtcert)=\rcvVm(X_{\nu^{\rm cert}})$ and $\rcvntool(X_{\nu^{\rm cert}})\le\rcvntool(\rcvtcert)$. By
Lemma~\ref{RCV:lem-coins}\,(iii) on each $\{\nu^{\rm cert}=n_l\}$, $l\ge0$,
$E[\rcvVm(\rcvtcert)]=E[\rcvVp(X_{\nu^{\rm cert}})]$. In a certificate state the turn indices of the outstanding requests
form a multiset with $\sum x_k\le M-x_1$, and an outstanding request of turn $k$ has value at most $c^m_k+q\psi_{k+1}
=\psi_k$; so they contribute at most $Kn$. A session in a tool call has a next turn $k\ge2$ and value
$\psi_k\le\psi^+$. So $\rcvVp(X_{\nu^{\rm cert}})\le Kn+\psi^+\rcvntool(X_{\nu^{\rm cert}})\le Kn+\psi^+\rcvntool(\rcvtcert)$
almost surely.

\emph{(L6)} Lemma~\ref{RCV:lem-N} with $\tau=\rcvtcert$ and $E[\rcvtcert]\le\rcvVp(0)/(1-\rho)$ gives
$E[\rcvntool(\rcvtcert)]\le N_1(w)$. With (L4), (L5) and (L2) this is the proposition. \qed

\subsubsection{Proof of Theorem~\ref{RCV:thm-R2} and of Corollary~\ref{RCV:cor-B}}\label{RCV:sec-pfR2}

Keep the notation of Sec.~\ref{RCV:sec-pfR}, with $\mu_1=1$. Steps 1 to 5 hold unchanged; only the count of Step 6
changes. Let $\Delta_n=E[\tau_n-\tau_1\wedge\tau_n]$.

\emph{The count.} If $a_l\rcvone\{k_l=K\}=1$ then, almost surely, $\tau_1\le\tau_l\le\tau_n$ (no request is outstanding
in $X_{n_l}$, and $X(\tau_l)=X_{n_l}$ almost surely by Lemma~\ref{RCV:lem-null}). Either $\tau_l=\tau_1$ (one $l$ at most), or $\tau_l>\tau_1$ and the session $j_l$, which has $T=K$
and is present just before $\tau_l$, is present at $\tau_1$ or arrives in $(\tau_1\wedge\tau_n,\tau_n]$. At
$\tau_1$ every session present is in a tool call. So $\sum_la_l\rcvone\{k_l=K\}\le1+\rcvntool(\tau_1)\rcvone\{\tau_1<\infty\}
+N_K(\tau_1\wedge\tau_n,\tau_n]$, and by Lemma~\ref{RCV:lem-wald} and Lemma~\ref{RCV:lem-N} (with (L1)):
\begin{multline*}
\sum_lE[a_l\rcvone\{k_l=K,m_l\ge1\}I_l]\\
\le \iota_1\big(1+N_1(w)\big)+\varepsilon_K\Delta_n,
\end{multline*}
\[E[\rcvIdle(0,\tau_n)] \le C'+\iota_1(1+N_1(w))+\varepsilon_K\Delta_n .\]

\emph{The time after $\tau_1$.} Lemma~\ref{RCV:lem-wb}\,(c) between $s=\tau_1\wedge\tau_n$ and $t=\tau_n$, with
$\rcvIdle(s,t)\le\rcvIdle(0,\tau_n)$: $\tau_n-\tau_1\wedge\tau_n\le\rcvIdle(0,\tau_n)+\rcvVm(\tau_1)\rcvone\{\tau_1<\tau_n\}
+A^m(\tau_1\wedge\tau_n,\tau_n]$ (on $\{\tau_1\ge\tau_n\}$ the left side is $0$). Taking expectations
(Lemma~\ref{RCV:lem-wald}): $(1-\rho)\Delta_n\le E[\rcvIdle(0,\tau_n)]+E[\rcvVm(\tau_1)]$. If a request is outstanding in
$X_0$, then almost surely $\tau_1$ is the time $\tau_{l_1}$ of the first emptying completion $l_1$ and
$X(\tau_1)=X_{n_{l_1}}$: by Step 2 of Sec.~\ref{RCV:sec-pfR} an instant with no outstanding request lies in some
$[\tau_l,\tau_l+I_l)$, $l\in\mathcal E$, and by Lemma~\ref{RCV:lem-null} $X(\tau_{l_1})=X_{n_{l_1}}$ almost surely. The
event $\{l_1=l\}$ is read from the first $n_l$ events, so it is in $\rcvG_{l-1}\subseteq\rcvG_l$, and by
Lemma~\ref{RCV:lem-coins}\,(iii) on each $\{l_1=l\}$, as in (L5),
$E[\rcvVm(\tau_1)]=E[\rcvVp(X(\tau_1))]\le\psi^+E[\rcvntool(\tau_1)]\le\psi^+N_1(w)$ (all sessions present at $\tau_1$ are in
tool calls, with next turns $\ge2$; Lemma~\ref{RCV:lem-N} with (L1)). If no request is outstanding in $X_0$, then
$\tau_1=0$, $X(0)=X_0$ almost surely and $E[\rcvVm(0)]=\rcvVp(0)\le\psi^+\rcvntool(0)\le\psi^+N_1(w)$. So
\[(1-\rho-\varepsilon_K)\Delta_n\le C'+\iota_1(1+N_1(w))+\psi^+N_1(w),\]
\begin{multline*}
E[\rcvIdle(0,\tau_n)]\le\\
\frac{(1-\rho)\big(C'+\iota_1(1+N_1(w))\big)+\varepsilon_K\psi^+N_1(w)}{1-\rho-\varepsilon_K}.
\end{multline*}

\emph{Assembly.} As in Step 7 with $\mu_1=1$: $(1-\rho)E[\tau_n]\le\rcvVp(0)+E[\rcvIdle(0,\tau_n)]$; divide by $1-\rho$
and let $n\to\infty$. This is Theorem~\ref{RCV:thm-R2}. \qed

\emph{Corollary~\ref{RCV:cor-B}.} The two sides are Proposition~\ref{RCV:prop-L} and Theorem~\ref{RCV:thm-R2} at $w=w^*$, where
$e^{-w^*/\rcvzb}\rcvVp(0)/((1-\rho)c_{\min})=\rcvzb/c_{\min}$. Both $C_{\rm low}$ and $C_2$ are $O(\rcvntool(0)+D_0+
\log\rcvVp(0))$ for fixed parameters and bounded $\iota_0$. \qed

\subsubsection{Numbers in the calibrated model, and a sanity simulation}\label{RCV:sec-num}

Calibrated data (App.\ \ref{CN:numbers}; as in App.\ \ref{BU:sec}): $x_k=e_k=2100+650(k-1)$ tokens, $K=60$,
$c^m_k=a+b(x_k-100)$, $c^h_k=c_{\min}=a+551b$ for $k\ge2$, $a=0.2469263$\,s, $b=66.877276\,\mu$s per token,
$q=14/15$, $\rcvzb=5$\,s, $M=300{,}000$. Then: $W_m=13.979362$\,s,
$c^m_1=0.380681$\,s, $c_{\min}=0.283776$\,s, $q^{K-1}=0.017067$, $\psi^+=28.0445$\,s (at $k=36$), $Kn=1{,}972.27$\,s.

\begin{table*}[t]
\centering\small
\caption{Calibrated Theorem~\ref{RCV:thm-R} constants across subcritical loads $\rho=\lambda/\lmiss$ (columns marked ``up'' are upper-bound losses rounded up).}\label{RCV:tab-const}
\begin{tabular}{rrrrrrr}
\toprule
$\rho$ & $\lambda$ (1/s) & $\iota_1$ (s, up) & $p_0$ & $\varepsilon_K$ (up) & $C'-\iota_0$ (s, up) & $(1-\rho)/(1-\rho-\varepsilon_K)$ (up)\\
\midrule
0.30 & 0.021460 & 4.52 & 0.8360 & 0.0017 & 61.5 & 1.0024\\
0.60 & 0.042920 & 4.12 & 0.7560 & 0.0031 & 36.5 & 1.0076\\
0.70 & 0.050074 & 4.00 & 0.7324 & 0.0035 & 33.0 & 1.0116\\
0.80 & 0.057227 & 3.89 & 0.7100 & 0.0038 & 30.3 & 1.0194\\
0.90 & 0.064381 & 3.79 & 0.6890 & 0.0042 & 28.2 & 1.0434\\
0.95 & 0.067957 & 3.74 & 0.6788 & 0.0044 & 27.4 & 1.0948\\
\bottomrule
\end{tabular}
\end{table*}

\paragraph{Size of each side.} Theorem~\ref{RCV:thm-R} for $\mu_1=1$ reads
$E[\rcvthit]\le(\rcvVp(0)+C'+\iota_1n_K(0))/(1-\rho-\varepsilon_K)$. Here $C'-\iota_0$ is a constant of the table (36.5\,s
at $\rho=0.60$), but \emph{$\iota_1n_K(0)$ is a term of the state at the cut and is not bounded by a constant}: a
session present at the cut with turn index $k$ adds $\iota_1q^{K-k}$, which at $\rho=0.60$ is 0.071\,s at $k=1$,
0.52\,s at $k=30$, 2.07\,s at $k=50$ and the full 4.12\,s at $k=K$. For 150 sessions that wait at turn $K=60$ the
work present is $\rcvVp(0)=441.8$\,s and $\iota_1n_K(0)=617.5$\,s: the term is larger than the work, and the bound is
2{,}761\,s, not the 1{,}205\,s that the formula without the term would give. In general
$\iota_1n_K(0)\le\iota_1n(0)$, and $\iota_1n_K(0)\le r^*\rcvVp(0)+\iota_1\cdot(\text{the number of requests that run at
the cut})$ with $r^*=\max_k\iota_1q^{K-k}/\psi_k$ ($1.40$ at $\rho=0.60$, attained at $k=K$), because a session that
waits or is in a tool call with turn index $k$ adds $\psi_k$ to $\rcvVp(0)$. In the 20 simulated states at a cut of
Sec.~\ref{RCV:sec-num} the term is small, 15.2 to 30.3\,s at $\rho=0.60$ (0.71 to 1.02 per cent of $\rcvVp(0)$), because few
of the sessions present are near turn $K$ ($n_K(0)=3.7$ to $7.4$ for 101 to 187 sessions); that is a property of
those states, not of the theorem.

Proposition~\ref{RCV:prop-L} for the serial server ($\kappa_s=1$) with $\rcvntool(0)=D_0=0$: $C_{\rm low}=Kn+\psi^+N_1(w^*)$
is 6{,}250\,s at $\rcvVp(0)=4{,}000$\,s and $\rho=0.60$, and the lower side is positive only from $\rcvVp(0)\approx
6{,}490$\,s ($\rho=0.60$) to $7{,}600$\,s ($\rho=0.95$) on; with
$\rcvntool(0)=7$, from $6{,}702$\,s ($\rho=0.60$) and $6{,}855$\,s ($\rho=0.70$) on. The
ratio of the smaller upper bound to the lower bound is 3.1 to 4.8 at $\rcvVp(0)=10^4$\,s, 1.09 to 1.12 at $10^5$\,s
and 1.010 to 1.012 at $10^6$\,s.

\paragraph{Sanity simulation (evidence only).} We simulate the calibrated model with the
serial server. A state at the cut is produced by 2{,}400\,s at $2.0\,\lmiss$ with 100 extra sessions on
$[1200,1260)$\,s; then independent futures from that same state are run at the level $\rho$, the remaining turn
counts drawn from their law given the turn index. \emph{So the simulator imposes (T8$^0$) by construction and does
not test it;} that the state reached by such a history obeys (T8$^0$) is the step that is not proved
(Sec.~\ref{RCV:sec-not}, item 2), and the bounds quoted for simulated states rest on it. For the state of seed 1 ($\rcvVp(0)=3{,}031$\,s, 158 requests
outstanding, 7 sessions in tool calls), 200 futures per level:
\begin{table*}[t]
\centering\small
\caption{Serial-server post-cut recovery sanity simulation from seed-1 cut state ($\rcvVp(0)=3{,}031$\,s, 158 outstanding requests, 7 sessions in tool calls; 200 futures per level $\rho$, imposing (T8$^0$) by construction).}\label{RCV:tab-sim}
\begin{tabular}{rrrrrr}
\toprule
$\rho$ & bound of Thm.~\ref{RCV:thm-R} (s) & simulated mean of $\rcvthit$ (s) & s.e. & mean$/$bound & $(\rcvVp(0)-\overline{\rcvVp(\rcvtcert)})/(1-\rho)$\\
\midrule
0.60 & 7{,}785 & 6{,}163 & 87 & 0.792 & 6{,}008\\
0.70 & 10{,}406 & 8{,}147 & 140 & 0.783 & 7{,}905\\
0.80 & 15{,}714 & 11{,}958 & 239 & 0.761 & 11{,}709\\
0.90 & 32{,}140 & 23{,}610 & 680 & 0.735 & 23{,}096\\
0.95 & 67{,}422 & 47{,}108 & 1{,}884 & 0.699 & 45{,}847\\
\bottomrule
\end{tabular}
\end{table*}
In these runs the first hit came before $\tau_1$ (200 of 200 runs at 0.60 to 0.80), shortly after $\rcvtcert$, with
$\rcvVp(\rcvtcert)$ between 628 and 739\,s on average and 5.7 to 7.1 sessions in tool calls at $\rcvtcert$ (at most 13),
against $N_1(w^*)\approx155$ to $191$: the upper bound is loose by the work still present at the first hit, which
the proof drops, and the bound on the sessions in tool calls is loose by a factor of about 25. For three small
states (one session at its last turn; the empty system; 12 sessions in tool calls before turn 59) the simulated mean
idle time before the first hit is 0.7 to 29.5\,s against bounds of 34 to 84\,s (2{,}000 futures each).

\emph{The ratio of the simulated mean to the bound is a property of the state, not of the bound.} The values 0.70
to 0.80 above belong to one deep, mixed state. An independent simulation ($N$ fresh sessions that wait at turn 1
at the cut, so $\rcvVp(0)=N\,W_m$; levels 0.60, 0.70, 0.95) never exceeded the bound and gave ratios of 0.80 to 0.82 at
$N=250$ ($\rcvVp(0)=3{,}495$\,s), 0.18 to 0.21 at $N=150$ ($\rcvVp(0)=2{,}097$\,s) and about 0.001 at $N=50$
($\rcvVp(0)=699$\,s; the first hit came after 2\,s on average). The time to the first hit depends on how the state is
made up (on the items of the outstanding requests against the pool), not only on $\rcvVp(0)$; the bound of
Theorem~\ref{RCV:thm-R} depends on the state through $\rcvVp(0)$, $n_K(0)$ and $\iota_0$ only. For the same reason the
quantity $\rcvVp(0)/(1-\rho)$ is the leading term of the upper bound and no more: Corollary~\ref{RCV:cor-B} makes it a
two-sided law only as $\rcvVp(0)\to\infty$, and its lower side is empty at these depths.

\subsubsection{What is not proved}\label{RCV:sec-not}
\begin{enumerate}[itemsep=1pt]
\item Nothing on a hit fraction over a time bin, on the time after which hits persist, or on the first empty instant.
\item Nothing for a model with two arrival rates as such: the results are for Model K started from the state at
the cut under (T8$^0$). That, after a change of rate, the law of the future given the history without the turn counts
is this law, is the Markov property of the model for a server that obeys (T9$^0$); it is not proved here. (A route,
not carried out: Lemma~\ref{RCV:lem-coins}\,(iii) at the number of completions by the cut time gives the law of the
unused coins; Lemma \ref{D:T1-LemR} at the cut time gives the residual tool times and the arrivals after it; what is
left is to show that the rule after the cut, with the history before it frozen, is again a rule that obeys the
hypotheses of (R0).) Definition \ref{A:modelK} itself lets the initial turn counts have any law; under another law
Theorem~\ref{RCV:thm-R} is not proved.
\item Servers that read turn counts; gates that hold sessions back; free mode; tool times that are not exponential.
\item A lower bound that speaks at depths below about 6{,}500\,s of work in the calibrated model.
\item The fluctuation of $\rcvthit$ (no central limit statement), and the depth at the cut as a function of the
history before the cut.
\item Nothing at $\rho=0$, and nothing for $\rho\ge\mu_1(1-\varepsilon_K)$.
\end{enumerate}

%% file: sections/lean/appB.tex
\providecommand{\supp}[1]{S.??}
\providecommand{\twin}[1]{}
\providecommand{\twinproved}[1]{}
\providecommand{\psref}[1]{\ifcsname r@#1\endcsname\ref{#1}\else\ref{#1}\fi}

\section{The gated model and the cap result}\label{app:capproofs}

This appendix defines the gated model, \modelK{} with a session cap, and proves Theorem~\ref{thm:cap}: the count and its
hit certificate (App.~\ref{appC1:count}) and the cap theorem with its lemmas (App.~\ref{appC1:t3s}) are proved in full.
The gate and the results of \modelK{} that these proofs use, transferred to the gated model, are proved in
App.~\ref{appC1:model} and~\ref{appC1:transfer}: the gate, the transfer, the memoryless residuals, the conditional laws,
the hit certificate from the previous completion and the fixed-rate work bound, with one routine measurability lemma
proved in App.~\ref{C:S-not}.
App.~\ref{appN:gated} proves the cap ceiling (Proposition~\ref{appN:prop-ceiling}); App.~\ref{CN:sec} proves the cap's rates under processor sharing (Corollary~\ref{CN:cor-T2}, App.~\ref{CN:sec}).
No statement of this appendix is about an engine.

The cap theorem, Theorem~\ref{C:T3S} (App.~\ref{appC1:t3s}), is stability in the weak sense: the admission queue is
empty at arbitrarily large times, almost surely; no stationary law is claimed. Its numbers, rounded down, are for the
calibrated model (App.~\ref{appC1:proxy}) with a unit-rate server, not engine measurements; \clause{T3SC8NONE}.
App.~\ref{appS:sec} proves a sharper certificate for the same rule, and its rates are the ones Sec.~\ref{sec:cap}
quotes; this appendix supplies the lemmas it uses. The special case in which $n$ of the largest contexts fit the pool
is Corollary~\ref{C:T3S-cor}, with its proof.

\subsection{The gated model}\label{appC1:model}

We use \modelK{} as App.~\ref{app:model} states it (Definition~\ref{def:modelK}): sizes with (H1), (H2), the pool
invariant (Inv), FCFS admission without skipping in the order of sends, LRU eviction on demand only with no refresh,
keep or free mode, the history $\mathcal E_\nu$ (the records of the first $\nu$ events with the data revealed at them;
a record is the time, the kind, the session, the request, the hit decision and the evicted items), the server's own
randomness $U$, the five independent families of driving data of (P5), and the conventions of App.~\ref{app:model}
for event states and for the state $X(u)$ after all events at times $\le u$. We index events by $\nu$, since $n$ is the
cap. A follow-up $r=(i,k+1)$ is sent at $S=L+Z_{i,k}$, where $L=L_{i,k}$ is the completion of its previous turn.

\begin{definition}[The gated class $\mathfrak X_n$\twin{C:G1-Def11}]\label{C:G1-Def11}
Fix a cap $n\ge1$.
\begin{enumerate}[(a),leftmargin=*,itemsep=1pt]
\item \emph{Data.} As in \modelK: Poisson($\lambda$) epochs; $B<\infty$ burst sessions at deterministic times; labels
fixed in advance; turn counts (fresh ones i.i.d., burst and initial ones given); size vectors obeying (H1), (H2); the tool
times $Z_{j,k}$ of all labels and all $k\le K$, initial residuals included; $U$. The five families are independent.
\item \emph{Initial state.} Finite and deterministic: at most $n$ \emph{active} sessions, each in a phase of \modelK{}
(waiting; running, possibly partly served; in a tool call with its residual); a finite \emph{admission queue} of initial
sessions in a given order, none of which has sent a request or holds an item; idle items in a given recency order;
(Inv). $n(0)\le n$ is the number of initially active sessions and $N_0\ge n(0)$ the number of all initial sessions,
active or queued (App.~\ref{app:model} writes $n(0)$ for the number of all initial sessions, which is $N_0$ here).
\item \emph{Phases.} A session is \emph{queued} from its arrival (time 0 for an initially queued one) until its gate
admission, \emph{active} from its gate admission (time 0 for an initially active one) until its final turn completes,
and \emph{present} from its arrival until its final turn completes. An active session is in a tool call or has exactly
one outstanding request; a queued session has no request and no item. (In keep mode the item of an ended session may
stay in the pool; the session is then not active.)
\item \emph{Events and records.} An \emph{arrival} (at a Poisson epoch or a burst time): the session joins the end of the
admission queue, its turn count and size vector are revealed, nothing is sent. A \emph{gate admission}: the head of the
admission queue becomes active and sends turn~1 at this event ($S_{j,1}$ is its time). A \emph{send} of turn $k+1$ at
the end $L_{j,k}+Z_{j,k}$ of a tool call, at which $Z_{j,k}$ is revealed. An \emph{admission} of the head waiting
request (with its hit decision and evictions) and a \emph{completion}, by the rules of \modelK. A completion's record has
no field that depends on finality: that the session ends, that no tool call starts and (free mode) that the item is not
inserted are changes of the state, fixed by the record and the revealed turn count.
\item \emph{Construction.} After the $\nu$-th event, at time $t_\nu$:
(G) if in the event state after the $\nu$-th event fewer than $n$ sessions are active and the admission queue is not
empty, the candidate is the gate admission of its head, at time $t_\nu$; otherwise the server fixes, as a measurable
function of $\mathcal E_\nu$ and $U$, a candidate admission or completion obeying the rules of \modelK, at a time
$\tau_{\nu+1}\in[t_\nu,\infty]$, and the rates on $[t_\nu,t_{\nu+1})$. The server's functions are defined on every
history; a candidate admission that is not the admission of the head at a state in which it fits is replaced by ``no
candidate admission'' (for a rule that is legal along its own paths this changes no process). The $(\nu+1)$-th event
is the earliest of the candidate, the next arrival and the next end of a tool call in progress. Objects at equal times
are ordered by a fixed strict total order of objects by kind and label in which a gate candidate comes first; the first
object in this order is the next event. A losing candidate is discarded, and a new one is fixed after the new event. A
member of $\mathfrak X_n$ may replace the hit decision at an admission by ``miss'' through a fixed measurable function
of $\mathcal E_\nu$ and $U$ (a \emph{miss-replacement rule}); the processes of the cap theorems have none, and their
hit decision is that of \modelK{} (\emph{the model's hit rule}).
\item \emph{(I) in $\mathfrak X_n$.} If after an event no gate admission is due by (G), no request runs and some request
waits, the server's candidate is the admission of the head, at the time of that event.
\end{enumerate}
\end{definition}

Rule (G) is a measurable function of $\mathcal E_\nu$: the active set and the queue are read from the records and the
revealed turn counts. So in every case the candidate is a measurable function of $\mathcal E_\nu$ and $U$. By induction
over $\nu$ each $\mathcal E_\nu$ is a measurable function of the data: the candidate is; so are the next arrival and the
finitely many ends of tool calls in progress; so is the first of finitely many objects in a fixed order.

\begin{remark}[The tie order and the gate\twin{C:G1-Rem-tie}]\label{C:G1-Rem-tie}
Item~\ref{A:modelK-con} of Definition~\ref{A:modelK} orders equal-time objects by a fixed strict total order. The
proof of the non-anticipation property (N) uses that removing an object that did not win leaves the winner unchanged,
which holds for the first object in such an order. Definition~\ref{C:G1-Def11} keeps it, with the gate candidate first. The server orders its own simultaneous events through successive
candidates, so the fixed order constrains only how the candidate is placed relative to the arrivals and the ends of
tool calls. A session holds one of the $n$ slots from its gate admission until its final turn completes, and that
completion frees the slot. So the gate must know that a completion is final, while in keep mode the engine of \modelK{}
is never told that a session ended: every cap theorem of this appendix assumes that the cap is enforced by a gate that
is told when a session ends. A gate that frees a slot after a time-out instead is not covered.
\end{remark}

\begin{lemma}[The gate\twin{C:G1-Lem12}]\label{C:G1-Lem12}
On every path of every member of $\mathfrak X_n$:
\begin{enumerate}[(a),leftmargin=*,itemsep=1pt]
\item at most $n$ sessions are active at every event state;
\item event times are non-decreasing, and if (G) holds after the $\nu$-th event, the $(\nu+1)$-th event is the gate
admission of the head, at time $t_\nu$. Hence every event state followed by an event other than a gate admission has
$n$ active sessions or an empty admission queue. On locally finite paths the same holds for the state $X(u)$, for
every $u\ge0$;
\item sessions pass the gate in queue order: the initially queued ones in their given order, then the others in the
order of their arrival events; in particular fresh labels pass in increasing order;
\item a gate admission is either the first event or the event right after an arrival, a final completion or a gate
admission, and it is at the time of that event; it never comes right after a non-final completion, a send or a request
admission; no record contains a gate admission together with another event;
\item (local finiteness) each session has at most $3K+1$ events: its arrival; its gate admission, which is the send of
turn 1; at most $K$ admissions, $K$ completions and $K-1$ sends. So on every path with finitely many Poisson epochs in
bounded intervals (almost surely under \textbf{(P)}: items~\ref{A:modelK-arr} to~\ref{A:modelK-tool} of
Definition~\ref{A:modelK}, that is, Poisson($\lambda$) fresh arrivals, i.i.d.\ turn counts and tool times $Z_c$
i.i.d.\ of law $P_Z$, with the initial residuals too i.i.d.\ of law $P_Z$ and independent of the rest), finitely many events occur in bounded time.
\end{enumerate}
\end{lemma}

\begin{proof}
(a) Initially at most $n$ are active. The active set grows only at a gate admission, by one session, and by (G) a gate
admission happens only after an event state with fewer than $n$ active.
(b) By induction over the construction, every object pending after the $\nu$-th event (the candidate, the arrivals not
yet occurred, the ends of tool calls in progress) is at a time $\ge t_\nu$: the $\nu$-th event was the earliest pending
object, and the objects created at it are at times $\ge t_\nu$ (a candidate by its rule; the end of a tool call at
$t_\nu+Z\ge t_\nu$). So event times are non-decreasing. If (G) holds, the gate candidate is at time $t_\nu$, no object is
earlier, and the tie order puts it first, so it is the next event. Hence an event state followed by a non-gate event
does not satisfy (G). For $X(u)$: on a locally finite path let $\nu$ be the last event at a time $\le u$ (event 0 is at
time 0). If (G) held after it, the $(\nu+1)$-th event would be at time $t_\nu\le u$, a contradiction.
(c) A gate admission removes the head of a first-in first-out queue, whose order is the initial order followed by the
order of the arrival events. Fresh labels are numbered in arrival order.
(d) Let the $(\nu+1)$-th event be a gate admission, so (G) holds after the $\nu$-th; let $\nu\ge1$ and let the $\nu$-th
event not be a gate admission. By (b), (G) failed after the $(\nu-1)$-th event, since otherwise the $\nu$-th event would
be a gate admission. A send, a request admission and a non-final completion change neither the active set nor the
queue, so after them (G) still fails. Hence the $\nu$-th event is an arrival (the queue grows) or a final completion (the
active set shrinks). The time is $t_\nu$ by (b). Each event of the construction is a single object, so no record
contains two.
(e) Count the events of each session. On such a path finitely many sessions have arrived by any finite time, and every
event at a time $\le t$ belongs to one of them.
\end{proof}

\paragraph{How the proofs below use the gate.} They use: at most $n$ active sessions at every event state
(Lemma~\ref{C:G1-Lem12}(a)); on the event that the admission queue is never empty after a time $t_1$, $n$ active
sessions in $X(u)$ at every $u\ge t_1$ (Lemma~\ref{C:G1-Lem12}(b)); that a final completion with a non-empty queue is
followed at the same instant by a gate admission that sends turn 1, that nobody is admitted while the cap is full, and
that no gate admission follows a non-final completion (Lemma~\ref{C:G1-Lem12}(b), (d) and
Definition~\ref{C:G1-Def11}(d)); that the fresh sessions admitted by $t$ are the labels $1,\dots,A(t)$
(Lemma~\ref{C:G1-Lem12}(c)); and that the record of a completion does not show whether a slot was freed
(Lemma~\ref{C:G1-Lem12}(d) and the records of Definition~\ref{C:G1-Def11}). An instant $u$ is \emph{cap-idle} if $X(u)$
has $n$ active sessions and all of them are in tool calls; cap-idleness is a property of the states $X(u)$. The
intermediate event state after a final completion and before its gate admission is never a state $X(u)$
(Lemma~\ref{C:G1-Lem12}(b)), so it does not enter the cap-idle set.

\subsection{The results of \modelK{} in the gated model}\label{appC1:transfer}

The proofs below use results of \modelK{} read in $\mathfrak X_n$. Proposition~\ref{C:G1-Prop} states which hold, and
its proof follows it.

\begin{lemma}[Routine measurability: the path in $\mathfrak X_n$\twin{C:G1-PathMeas}]\label{C:G1-PathMeas}
Let $Y$ be a member of $\mathfrak X_n$, either mode, and let $N(t)$ be the number of Poisson epochs in $(0,t]$.
(a) The path of $Y$ is a measurable function of the initial state $s$, its admission queue included, and of the other
driving data and $U$, written $\xi$.
(b) For every deterministic $t\ge0$ the path of $Y$ up to $t$ is a measurable function of the Poisson epochs in
$[0,t]$, the turn counts and size vectors of the sessions arrived by $t$ (initial sessions, active or queued, and burst
sessions included), $U$ and the tool times. On $\{N(t)=\ell\}$ only $T_1,\dots,T_\ell$ among the fresh turn counts, and
only the tool times of the sessions arrived by $t$, enter.
\end{lemma}
\noindent\textit{Proof.} Routine: Lemma~\ref{C:G1-PathMeas-proof} reads the proof of Lemma~\ref{A:T1-PathMeas} line by
line in $\mathfrak X_n$, with rule (G) of Definition~\ref{C:G1-Def11}(e) in the candidate, Remark~\ref{C:G1-Rem-tie} for
the tie order and Lemma~\ref{C:G1-Lem12}(b) for the event times. The lemma is used in parts (b) and (d) of
Proposition~\ref{C:G1-Prop}.

\begin{proposition}[The transfer\qstatus{G1}{; }{}\twin{C:G1-Prop}]\label{C:G1-Prop}
Let $X$ be a member of $\mathfrak X_n$ (Definition~\ref{C:G1-Def11}). The following results of \modelK, read in
$\mathfrak X_n$ (``present'' as in Definition~\ref{C:G1-Def11}(c), the class of processes of \modelK{} replaced by
$\mathfrak X_n$), hold for $X$, in either mode:
\begin{enumerate}[(a),leftmargin=*,itemsep=1pt]
\item the construction, and the non-anticipation property (N) in both its clauses (App.~\ref{app:model},
\ref{A:ST-N}): on the event that the tool call $(m,k)$ has not ended by $t$, the path up to $t$ equals the path up to
$t$ of the process built from the same data with $Z_{m,k}=+\infty$; and the path up to $t$ does not depend on arrivals
after $t$;
\item the conditional laws of Lemma~\ref{D:ST-A0p} (its part (i) is also Lemma~\ref{A:ST-A0p});
\item the hit rule (Lemma~\ref{A:ST-A1}) and the certificates of \modelK{} built on it that this paper prints, the miss
certificate at the send (Lemma~\ref{A:ST-A2b}) and the hit certificate from the previous completion
(Lemma~\ref{D:ST-A2c}), for a member with no miss-replacement rule;
\item the finite-replacement lemma, Lemma~\ref{A:T1-LemG}, and, under (P) with $Z\sim\mathrm{Exp}(\bar z)$ for
all tool times and (P5), the memoryless-residual lemma, Lemma~\ref{D:T1-LemR}, with its remark on random lists:
for a stopping time $\tau$ and pairwise distinct $\mathcal F_\tau$-measurable indices of tool calls, on $\{\tau<\infty\}$
and on the event that none of them has ended at $\tau$, the residuals at $\tau$ are, given $\mathcal F_\tau$, i.i.d.\
$\mathrm{Exp}(\bar z)$ and independent of the shifted arrival process after $\tau$, which has the law of a
Poisson($\lambda$) process with i.i.d.\ marks of the law of $T$;
\item the work bound of Lemma~\ref{A:T1-StepL0a} and the statement of Lemma~\ref{A:T1-StepL0b}: under (I)
of Definition~\ref{C:G1-Def11}(f), on locally finite paths, the set of instants at which some request waits and none
runs is countable.
\end{enumerate}
No truncation of the server's rules is needed for these results. The other results of \modelK{} are not transferred;
the end of the proof lists those that do not hold as written in $\mathfrak X_n$ and those not checked there.
\end{proposition}
\begin{proof}
For each result we give what changes in its proof in App.~\ref{app:model}; every other line goes through as written,
for the reason given.

\emph{(a) The construction and (N).} The definitions change: turn 1 of $j$ is sent at its gate admission, not at its
arrival; a session is present from its arrival, queued until its gate admission and active from then on, and only an
active session has an outstanding request; the ordered events include gate admissions; the construction is that of
Definition~\ref{C:G1-Def11}(e); (I) is that of Definition~\ref{C:G1-Def11}(f); local finiteness is
Lemma~\ref{C:G1-Lem12}(e). The statement of (N) is unchanged. Its proof uses only that the candidate is a measurable
function of $\mathcal E_\nu$ and $U$, that the exogenous objects are the arrivals and the ends $L+Z$ of tool calls, and
a fixed tie order; Definition~\ref{C:G1-Def11} keeps all three, and the gate admission is endogenous. Two phrases are
read in $\mathfrak X_n$. ``The candidates agree'': the candidate is the gate admission of the head at $t_\nu$ when (G)
holds and the server's candidate otherwise, and both are the same measurable function of $\mathcal E_\nu$ and $U$ in the
process $X$ and in the process $X'$ built with $Z_{m,k}=+\infty$. ``After the tie rule'': the order of
Definition~\ref{C:G1-Def11} is the same in $X$ and $X'$; the end of $(m,k)$, moved to $+\infty$ in $X'$, did not win in
$X$, and removing an object that did not win from a fixed total order leaves the winner unchanged. One sentence, which
the proof in \modelK{} leaves implicit and which does not come from the gate, makes the equality two-sided: if the end
of $(m,k)$ is the $\nu'$-th event of $X$, at a time $>t$, every other object pending after $\nu'-1$ events is at a time at
least as large, and these objects are the same in $X'$; so the $\nu'$-th and every later event of $X'$ is at a time
$>t$, and $X'$ has no event at a time $\le t$ beyond its first $\nu'-1$, which are those of $X$. The second clause goes
through as written: an arrival enters only through its time and the data revealed at it, and rule (G) and the server
read only sessions that have arrived, so an arrival after $t$ decides neither whether the next event is at a time $\le t$
nor which event that is. Hence (N) holds in both clauses, and so does the induction ``as long as none of the first $\nu$
events is the end of a tool call in $\Gamma$, the first $\nu$ events agree'', for every finite set $\Gamma$ of tool
calls.

\emph{(b) Lemma~\ref{D:ST-A0p}.} No line changes. The proof uses (N) (in part (ii) at $L_{i,k}$), the path
measurability of Lemma~\ref{C:G1-PathMeas} ((b) in part (i); (a) in part (ii), for the process with $Z_{i,k}=+\infty$,
whose path is then a measurable function of the data other than $Z_{i,k}$), local finiteness
(in part (i) only for the Poisson epochs) and the independence of the five families; $\mathfrak X_n$ adds no datum and
no family. One sentence of the proof of part (i) (as Lemma~\ref{A:ST-A0p} prints it) mentions arrivals and is true as
written: ``the path up to $t$ is a function of the epochs $\le t$, of the turn counts and sizes of the sessions arrived
by $t$ (burst and initial ones included), of $U$ and of the tool times'' holds by the second clause of (N) and by
Lemma~\ref{C:G1-PathMeas}(b), the initial sessions including the initially queued ones, whose data are given. The
lemma of \modelK{} has a further part, on
one tool time at a deterministic time; this paper does not print it, and no proof here uses it.

\emph{(c) The hit rule and its certificates.} No line of the hit rule (Lemma~\ref{A:ST-A1}) changes. Its proof uses only the rules for requests that
have been sent (FCFS without skipping in send order, (Inv), LRU on demand only, no refresh, the two modes), (H1), (H2)
and that a session has at most one outstanding request; the gate changes none of these. It only fixes the event at which
turn 1 is sent; turn 1 then enters the send order at its send like any request; a queued session has no request and no
item; and $r=(i,k+1)$ is a follow-up whose previous completion is an event. Lemma~\ref{A:ST-A2b}: as the hit rule; its proof
uses the hit rule, FCFS and the definitions of $\mathrm{Out}$ and $D^-$. Lemma~\ref{D:ST-A2c}: its proof
reads ``if it was sent before $L$, $j$ is present at $L$; if in $(L,S)$, $j$ is present at $L$ or arrives in $(L,S)$''.
With ``present'' as in Definition~\ref{C:G1-Def11}(c) (from the arrival, queued sessions included) this is true: a
session that sends at an event in $(L,S)$ has arrived before that send and has not ended before it. The other
certificates of \modelK{} are not printed in this paper, and no proof here uses them. (The gate gives a sharper hit
certificate, Corollary~\ref{C:G1-Cor32}.)

\emph{(d) The finite-replacement and memoryless-residual lemmas.} In the finite-replacement lemma the process and its finite replacement $Y'$ are members of $\mathfrak X_n$.
Part (i) is unchanged: ``the candidates agree (the same measurable function of $\mathcal E_\nu$ and $U$)'' covers rule
(G), as in (a). Part (ii) is unchanged: it uses (i) and that a tool call starts at a completion event or at time 0,
which $\mathfrak X_n$ keeps (a gate admission starts no tool call). Part (iii) uses the second clause of (N), which holds
for $Y'\in\mathfrak X_n$ by (a), and Lemma~\ref{C:G1-PathMeas}(b), applied to $Y'$; ``the sessions arrived by $t$ are the
initial ones, the bursts with times $\le t$ and the
fresh labels $1,\dots,\ell$'' includes the queued sessions, initial or arrived, whose turn counts and sizes lie in the
$\sigma$-algebra $\mathcal K_\ell$ of that part; its independence statement uses the same coordinates of the same five
families. This appendix prints the memoryless-residual lemma for $X$ (Lemma~\ref{D:T1-LemR}); its proof uses of the
process only the construction, local finiteness, the proof of Lemma~\ref{A:LF-Lem6} and (P), (P5), so it is read here
line by line with the process a member of $\mathfrak X_n$. Step~1 (deterministic time and indices) reads Steps~1 to 4
of the proof of Lemma~\ref{A:LF-Lem6} in $\mathfrak X_n$: their induction over events is that of (a); a gate admission
neither starts nor ends a tool call, so a tool call starts at a completion or at time~0, and each start and end is 0,
$+\infty$ or the time of an event; the tool calls of a queued session have not started, which the path shows; each
$\mathcal E_\nu$ is a measurable function of the data (the paragraph after Definition~\ref{C:G1-Def11}); and
$\mathfrak X_n$ adds no datum and no family, so the independence of Step~2 of that proof uses the same coordinates of
the same five families, the turn counts and sizes of the queued sessions lying in $\mathcal K_\ell$; the rest of Step~1
uses the residual convention, which concerns tool calls only, and $P(Z>v)=e^{-v/\bar z}$. Step~2 (a countable decomposition over the values of the indices) is unchanged. Step~3 (stopping times) is
unchanged, with the local finiteness of Lemma~\ref{C:G1-Lem12}(e) in ``no event and no Poisson epoch lies in
$(\tau,\tau_m]$ for $m$ large'' (gate admissions at time $\tau$ are not in $(\tau,\tau_m]$), and with ``each start and end
of a listed tool call is 0, $+\infty$ or the time of an event (a completion, a send)'', which holds because a gate
admission neither starts nor ends a tool call. The remark on random lists is unchanged. So the memoryless-residual
lemma holds for every member
of $\mathfrak X_n$ under (P) with exponential tool times and (P5).

\emph{(e) Lemma~\ref{A:T1-StepL0}.} The first sentence of the proof of its part (b) is unchanged: if no request
runs, the reservations are 0, every idle item can be evicted, and the head has $e\le\Emax\le\poolM$, so it is
admissible. Its second sentence (``by (I) it is admitted at once, so such instants are admission instants, and there are
finitely many in bounded time'') becomes: by (G) and
(I) of Definition~\ref{C:G1-Def11}, every event after this state at the same time is a gate admission (which sends a
turn~1 that joins the waiting requests behind the head and starts no request) or an arrival or a send that wins a tie
(neither starts a request), until the head is admitted, still at that time; by local finiteness
(Lemma~\ref{C:G1-Lem12}(e)) this takes finitely many events. So a state in which some request waits and none runs is
never the state $X(u)$ of an instant $u$; such states are current only at event times, finitely many in bounded time, and
the set of instants in question is countable. Its part (a) is unchanged: the miss-valued remaining work $V^m(a)$ counts the
unsent turns of every present session, queued ones included, the arrival term counts every arrival in $(a,b]$, and
service goes only to sent requests.

\emph{Also used, unchanged.} The normalization of the costs and rates by the upper rate bound (App.~\ref{app:model},
\ref{A:UI-Lem0p}) rescales rates and works and does not use the gate. Lemma~\ref{A:UI-Lem0p} is stated under (C), (R),
(Hi) and (U$_\infty$); it serves for the two-sided fixed rate (W$_\mu$) of the paragraph \emph{The fixed-rate work bound} below because its proof only divides every cost and rate by $\muhi$, and
App.~\ref{app:model} names the same rescaling with the lower bound the normalization of the fixed-rate case. The lemma on
completions in a window (App.~\ref{app:model}, \ref{A:UI-LemC}: a request that completes in $(a,a+\ell]$ runs in $X(a)$
or is admitted after $a$ and receives its whole work in the window) holds since turn 1 of a session gate-admitted after
$a$ is of the second kind; no proof of this appendix uses it. That under unit rate
the busy time $\mathrm{Busy}(t)$ (defined below) equals the work delivered in $[0,t]$ uses only the condition on the rates, which is
the same in $\mathfrak X_n$ (when (G) holds no rate is fixed, and the interval $[t_\nu,t_{\nu+1})$ is empty). Hitting
times of sets of states are stopping times, since $u\mapsto X(u)$ is right-continuous, piecewise constant and adapted
with locally finitely many jumps (Lemma~\ref{C:G1-Lem12}(e)). The dummy indices $(N(u)+l,1)$ of the proofs of Lemmas~\ref{D:T1-LemR} and~\ref{C:T3-LemS4} below are tool calls of fresh
labels not yet arrived at $u$, so they have not started, in $\mathfrak X_n$ as in \modelK.

\emph{No truncation.} In \modelK{} the server's rate rule and admission rule are truncated (App.~\ref{app:model}) only
because the exit bound applies the lemma on completions in a window to the forced-miss process, whose histories $X$ never has; the cap
theorems have no such process. Every rate bound, FCFS, (Inv) and (I) used below is applied to $X$ on its own path, where
the hypotheses give it; the cap holds on every history by rule (G) (Lemma~\ref{C:G1-Lem12}(a)); and of the
finite-replacement processes $Y'$ (Lemma~\ref{A:T1-LemG}), the proofs of (N) and of the finite-replacement and
memoryless-residual lemmas use only that the candidate is one
measurable function of $(\mathcal E_\nu,U)$ and that the path of $Y'$ is measurable in the data. That $Y'$ exists is the
sentence of Definition~\ref{C:G1-Def11}(e) on histories. A truncation, or an argument in its place, is needed only for
a step that applies a rate bound along a process other than $X$.

\emph{What is not transferred.} The low hit probability statement of \modelK{} (not printed here) and the remark that no hit certificate is
measurable at $L$ use that ``each of these fresh sessions sends its first request before $S$'', which is false in
$\mathfrak X_n$, since an arrival during the tool call may stay queued (this is the mechanism the gate removes). The
persistence statements of \modelK{} (not printed here), the exit bound, the first step of the upper side and the first two steps
of the lower side's population count use that a present session is in a tool call or has an outstanding request
($\outreq=n-n_{\rm tool}$), which fails for queued sessions; in $\mathfrak X_n$ they must be restated with ``active''
before any use. The coupling lemma, the drift lemma and the remaining steps of the proof of the threshold theorem for a
fixed rate were not checked in $\mathfrak X_n$. None of these is used in this appendix.
\end{proof}

\paragraph{The memoryless residuals.} Lemma~\ref{D:T1-LemR} is stated for \modelK{} (Definition~\ref{A:modelK}) under
hypothesis (K) (i.i.d.\ $\mathrm{Exp}(\bar z)$ tool times, initial residuals included) with the independence (P5) of
item~\ref{A:modelK-ind} and a server fixed by item~\ref{A:modelK-con} (the setting of \ref{D:LT-sec1}), with this
notation. The filtration $(\mathcal F_t)$ is generated by the arrival epochs $\le t$, the
turn counts and size vectors of the sessions arrived by $t$ (the initial ones at 0), $U$ and the path up to $t$. For a
tool-call index $c=(j,k)$, $L_c$ is its start (the completion of $(j,k)$), $\Gamma_c$ its end (the send of
$(j,k+1)$), $R_c(t)=\Gamma_c-t$ its residual at a time $t$ at which it is in progress and $R_c(t)=Z_c$ if it has not
started; $O_c(t)=\{\Gamma_c>t\}$. $\Pi_\tau$ is the configuration of Poisson epochs after $\tau$, shifted by $-\tau$ and
marked by the turn counts of their sessions; $\Pi$ is a Poisson($\lambda$) configuration with i.i.d.\ marks of the law
of $T$. Proposition~\ref{C:G1-Prop}(d) reads the lemma for a member of $\mathfrak X_n$.

\begin{lemma}[Memoryless residuals at stopping times\twin{D:T1-LemR}]\label{D:T1-LemR}
Let $Y$ be $X$ or the all-hit network $Y$ of App.~\ref{PR:sec-set} (\modelK{} with $\poolM=+\infty$ on the same
driving data, unit-rate processor sharing), with its filtration $(\mathcal F^Y_t)$ (the generators
of $\mathcal F_t$ with the path of $Y$). Let $\tau$ be an $(\mathcal F^Y_t)$-stopping time and $\mu_1,\dots,\mu_n$
$\mathcal F^Y_\tau$-measurable random tool-call indices, pairwise distinct on $\{\tau<\infty\}$. Then
$O_{\mu_i}(\tau)\cap\{\tau<\infty\}\in\mathcal F^Y_\tau$, and for every $A\in\mathcal F^Y_\tau$, all
$u_1,\dots,u_n\ge0$ and every bounded measurable function $f$ of a marked configuration,
\begin{multline}\label{D:T1-eqR}
E\Big[\mathbf 1_{A\cap\{\tau<\infty\}}\prod_{i=1}^n\mathbf 1\{\Gamma_{\mu_i}>\tau,\ R_{\mu_i}(\tau)>u_i\}\,
f(\Pi_\tau)\Big]\\
=e^{-(u_1+\dots+u_n)/\bar z}\,E[f(\Pi)]\\
\times P\Big(A\cap\{\tau<\infty\}\cap\textstyle\bigcap_iO_{\mu_i}(\tau)\Big).
\end{multline}
So, on $\{\tau<\infty\}\cap\bigcap_iO_{\mu_i}(\tau)$, conditionally on $\mathcal F^Y_\tau$, the residuals
$R_{\mu_1}(\tau),\dots,R_{\mu_n}(\tau)$ and $\Pi_\tau$ are independent, the residuals are i.i.d.\ $\mathrm{Exp}(\bar
z)$, and $\Pi_\tau$ has the law of $\Pi$. The same holds for an $\mathcal F^Y_\tau$-measurable random finite list of
indices (for instance all tool calls in progress at $\tau$), ordered by (label, $k$): decompose over the event that the
list has length $n$.
\end{lemma}
\begin{proof}
\emph{Step 1 (deterministic time, deterministic indices).} Fix $t\ge0$, distinct $c_1,\dots,c_n$, $u_1,\dots,u_n\ge0$
and $A\in\mathcal F^Y_t$. First let $Y=X$ and $c_i\notin\mathcal C_0$. The setting is (K$_{\rm fm}$) with
$P_Z=\mathrm{Exp}(\bar z)$, and its server fixes its candidates by item~\ref{A:modelK-con} of
Definition~\ref{A:modelK}, as a measurable function defined on every history. The proof of Lemma~\ref{A:LF-Lem6} (not only its statement)
uses of (R$_{\rm loc}$) nothing more (its list of hypotheses used, at its start, reads (R$_{\rm loc}$) only so that the
construction of item~\ref{A:modelK-con} is defined on every history, also for the modified processes; the rest uses
the independence and the laws of items~\ref{A:modelK-ind} and~\ref{A:modelK-tool}), so its conclusion holds here; in this sense apply Lemma~\ref{A:LF-Lem6a} with $\mathcal E=A$ and
$g_i=\mathbf 1_{(u_i,\infty)}$. For every $\theta\ge0$, $\bar G_>(\theta)=e^{-\theta/\bar z}>0$ and
$\nu_\theta(g_i)=P(Z-\theta>u_i\mid Z>\theta)=e^{-u_i/\bar z}=P_Z(g_i)$. So $\kappa_i=e^{-u_i/\bar z}\mathbf
1\{s_i\ne{\rm end}\}$ and, as $\{s_i\ne{\rm end}\}=O_{c_i}(t)$, $\prod_i\kappa_i=e^{-\sum_iu_i/\bar z}\mathbf
1_{\bigcap_iO_{c_i}(t)}$; the left side of~\eqref{A:LF-61} is that of~\eqref{D:T1-eqR} at $\tau=t$. So~\eqref{A:LF-61}
is~\eqref{D:T1-eqR} at a deterministic time with deterministic indices, and $O_{c_i}(t)\in\mathcal F_t$ by
Lemma~\ref{A:LF-Lem6a}. If some $c_i\in\mathcal C_0$, which the statement of Lemma~\ref{A:LF-Lem6} excludes, its proof goes through with
$c_i$ in the list: such a tool call is in progress from time~0 until its end $Z_{c_i}$, an event of the path, so in
Step~1 of that proof $L'_i=0$, $\varepsilon_i=1$ and $\theta_i=t$, in Step~2 the $\sigma$-algebra $\mathcal K_\ell$
omits $Z_{c_i}$, and in Step~4 $\theta_i=t$; Steps~2 and~4 use of $Z_{c_i}$ only that it has law $P_Z$ and
is independent of the other tool times and of the other four families, which the setting gives (all tool times, initial
residuals included, are i.i.d.\ $\mathrm{Exp}(\bar z)$). The computation above then holds with $a_i=t$. Finally, $Y$,
the all-hit network of the statement, is \modelK{} with $\poolM=+\infty$ on the same driving data, with the unit-rate
processor-sharing server; neither Lemma~\ref{A:LF-Lem6} nor its proof uses that the pool is finite (of the process
they use only the construction and Lemma~\ref{A:LL-FactLF}, which counts events by requests), so Step~1 holds for this
$Y$ with $(\mathcal F^Y_t)$ in place of $(\mathcal F_t)$.

\emph{Step 2 ($\mathcal F^Y_t$-measurable indices).} For a deterministic $t$ and $\mathcal F^Y_t$-measurable distinct
$\mu_i$: for each $n$-tuple $\mathbf c$ of distinct indices, $\{\mu=\mathbf c\}\in\mathcal F^Y_t$, and on it
$O_{\mu_i}(t)=O_{c_i}(t)$ and $R_{\mu_i}(t)=R_{c_i}(t)$. Apply Step 1 to $A\cap\{\mu=\mathbf c\}$ and sum over the
countably many $\mathbf c$ (dominated convergence). Also $O_{\mu_i}(t)=\bigcup_{\mathbf c}(\{\mu=\mathbf c\}\cap
O_{c_i}(t))\in\mathcal F^Y_t$.

\emph{Step 3 (stopping times).} Let $\tau_m=2^{-m}\lceil2^m\tau\rceil$ on $\{\tau<\infty\}$, so $\tau_m\ge\tau$ and
$\tau_m\downarrow\tau$. For a dyadic $d$: $A\cap\{\tau_m=d\}=(A\cap\{\tau\le d\})\cap\{\tau>d-2^{-m}\}\in\mathcal F^Y_d$,
because $A\cap\{\tau\le d\}\in\mathcal F^Y_d$ ($A\in\mathcal F^Y_\tau$) and $\{\tau>d-2^{-m}\}\in\mathcal
F^Y_{d-2^{-m}}\subseteq\mathcal F^Y_d$. In the same way, for a set $Q$ of index values, $\{\mu_i\in Q\}\cap\{\tau_m=d\}
\in\mathcal F^Y_d$, so $\mu_i$ restricted to $\{\tau_m=d\}$ is $\mathcal F^Y_d$-measurable. Step 2 asks for indices that
are $\mathcal F^Y_d$-measurable and pairwise distinct on all of $\Omega$, so extend them off $\{\tau_m=d\}$ by fixed
distinct indices: $\mu^{(d)}_i=\mu_i$ on $\{\tau_m=d\}$ and $\mu^{(d)}_i=(N(d)+i,1)$ off it (fresh labels not arrived by
$d$). The $\mu^{(d)}_i$ are $\mathcal F^Y_d$-measurable ($\{\tau_m=d\}\in\mathcal F^Y_d$, and $N(d)$ is read from the
epochs $\le d$) and pairwise distinct everywhere (on $\{\tau_m=d\}\subseteq\{\tau<\infty\}$ because the $\mu_i$ are;
off it because the labels $N(d)+i$ differ). Both sides of~\eqref{D:T1-eqR} in Step 2 at $d$ with the event
$A\cap\{\tau_m=d\}$ carry the factor $\mathbf 1_{A\cap\{\tau_m=d\}}$, on which $\mu^{(d)}_i=\mu_i$, so the integrand is
unchanged when $\mu_i$ is replaced by $\mu^{(d)}_i$. First let $f$ be bounded, continuous in the first $J$ shifted
epochs and a function of these and of the first $J$ marks only. Step 2 at each $d$, summed over $d$, gives
\begin{multline*}
E\Big[\mathbf 1_{A\cap\{\tau<\infty\}}\prod_i\mathbf 1\{\Gamma_{\mu_i}>\tau_m,\\
R_{\mu_i}(\tau_m)>u_i\}f(\Pi_{\tau_m})\Big]\\
=e^{-\sum u_i/\bar z}E[f(\Pi)]\\
\times P\Big(A\cap\{\tau<\infty\}\cap\textstyle\bigcap_i\{\Gamma_{\mu_i}>\tau_m\}\Big).
\end{multline*}
Let $m\to\infty$. By local finiteness (Lemma~\ref{A:LL-FactLF}), on $\{\tau<\infty\}$ there is a random $m_0$ such that
no event and no Poisson epoch lies in $(\tau,\tau_m]$ for $m\ge m_0$. Each $L_{\mu_i}$ and $\Gamma_{\mu_i}$ is $0$,
$+\infty$ or the time of an event. So for $m\ge m_0$: $\{\Gamma_{\mu_i}>\tau_m\}=\{\Gamma_{\mu_i}>\tau\}$ and
$\{L_{\mu_i}>\tau_m\}=\{L_{\mu_i}>\tau\}$; on $\{L_{\mu_i}>\tau\}$, $R_{\mu_i}(\tau_m)=Z_{\mu_i}=R_{\mu_i}(\tau)$; on
$\{L_{\mu_i}\le\tau<\Gamma_{\mu_i}\}$, $R_{\mu_i}(\tau_m)=\Gamma_{\mu_i}-\tau_m\uparrow\Gamma_{\mu_i}-\tau=
R_{\mu_i}(\tau)$, so $\mathbf 1\{R_{\mu_i}(\tau_m)>u_i\}\to\mathbf 1\{R_{\mu_i}(\tau)>u_i\}$ (for $x_m\uparrow x$,
$\mathbf 1\{x_m>u\}\to\mathbf 1\{x>u\}$). The first $J$ epochs after $\tau_m$ are those after $\tau$, so their shifted
values converge and the marks agree: $f(\Pi_{\tau_m})\to f(\Pi_\tau)$. Dominated convergence on both sides
gives~\eqref{D:T1-eqR} for such $f$.

\emph{Every bounded measurable $f$.} Fix $A$ and $u$. Both sides of~\eqref{D:T1-eqR}, as functions of $f$, are
integrals of $f$ against finite measures on marked configurations. They agree for every $J$ on the bounded functions of
the first $J$ epochs and marks that are continuous in the epochs, so the two measures have the same finite-dimensional
laws and agree. \emph{Measurability of $O_{\mu_i}(\tau)$.} For deterministic $c$, $s\mapsto\mathbf 1\{\Gamma_c>s\}$ is
adapted and right-continuous, hence progressive, so $\{\Gamma_c>\tau\}\cap\{\tau<\infty\}\in\mathcal F^Y_\tau$;
decompose over the values of $\mu_i$ as in Step 2. \emph{Conditional law.} With $f$ fixed and $u$ varying,
\eqref{D:T1-eqR} identifies the joint survival function of the residuals; with the extension in $f$, the sets
$\prod_i(u_i,\infty)\times Q$ form a $\pi$-system generating the product $\sigma$-algebra and containing the whole space
($u_i=0$; on $\bigcap_iO_{\mu_i}(\tau)$ every residual is $>0$ a.s.). By Dynkin's theorem the conditional joint law is
$\mathrm{Exp}(\bar z)^{\otimes n}\otimes\mathrm{law}(\Pi)$. For a random list, decompose over the
$\mathcal F^Y_\tau$-event that the list has length $n$ and order it by (label, $k$); each entry is then
$\mathcal F^Y_\tau$-measurable.
\end{proof}

\paragraph{Conditional laws and a hit certificate.} In the setting of Lemma~\ref{D:T1-LemR}: for a follow-up
$(i,k+1)$, $X^{(i,k)}$ is the process built from the same data with $Z_{i,k}$ replaced by $+\infty$,
$(\mathcal F^{(i,k)}_t)$ its filtration, and $\mathcal H_{i,k}=\mathcal F^{(i,k)}_{L_{i,k}}$: the history up to the
completion of turn $k$ of $i$, without the length of the tool call that starts there.

\begin{lemma}[Conditional laws\twin{D:ST-A0p}]\label{D:ST-A0p}
Under the hypotheses above:
(i) For every $(\mathcal F_t)$-stopping time $\tau$, on $\{\tau<\infty\}$, the configuration $\Pi_\tau$ is independent
of $\mathcal F_\tau$ and has the law of $\Pi$. The same holds for $(\mathcal F^{(i,k)}_t)$.
(ii) $L_{i,k}$ is an $(\mathcal F^{(i,k)}_t)$-stopping time; on $\{L_{i,k}<\infty\}$, $Z_{i,k}$ is independent of
$\mathcal H_{i,k}\vee\sigma(\Pi_L)$, where $L=L_{i,k}$, and has the law of $Z$. This holds for every label $i$, fresh
or initial.
\end{lemma}
\begin{proof}
(i) Deterministic $t$ first. By the second clause of Lemma~\ref{A:ST-N} and Lemma~\ref{A:T1-PathMeas}(b), the path up to $t$ is a function of the epochs $\le t$, of the turn
counts and sizes of the sessions arrived by $t$ (initial ones included), of $U$ and of the tool times. Let $N(t)$ be
the Poisson count. For $A\in\mathcal F_t$, $A\cap\{N(t)=n\}$ lies in $\sigma(\text{epochs}\le t,\ T_1,\dots,T_n,\
\text{initial turn counts},\ \text{sizes},\ U,\ Z)$, which is independent of (epochs after $t$,
$T_{n+1},T_{n+2},\dots$) by independent Poisson increments and (P5). Summing over $n$ gives the claim at $t$. For a
stopping time, let $\tau_m=2^{-m}\lceil2^m\tau\rceil$; for $A\in\mathcal F_\tau$ and a dyadic $d$, $A\cap\{\tau_m=d\}
\in\mathcal F_d$, so $E[\mathbf 1_A\mathbf 1\{\tau<\infty\}f(\Pi_{\tau_m})]=P(A\cap\{\tau<\infty\})\,Ef(\Pi)$ for
every bounded $f$ that is continuous in the first $J$ shifted epochs and depends on the first $J$ marks. As
$m\to\infty$, $\tau_m\downarrow\tau$; no epoch lies in $(\tau,\tau_m]$ for $m$ large (local finiteness), so the first
$J$ epochs after $\tau_m$ are those after $\tau$, their shifted values converge, and the marks agree. Dominated
convergence gives the identity at $\tau$. Such $f$ determine the law. The argument for $\mathcal F^{(i,k)}$ is the same
($X^{(i,k)}$ obeys (P5) with one tool time fixed at $+\infty$; the proof used only the independence of the families).

(ii) $L_{i,k}$ is the same in $X$ and $X^{(i,k)}$ (Lemma~\ref{A:ST-N}), and it is a completion time of $X^{(i,k)}$,
whose path up to $t$ is $\mathcal F^{(i,k)}_t$-measurable, so $\{L_{i,k}\le t\}\in\mathcal F^{(i,k)}_t$. Every
$\mathcal F^{(i,k)}_t$ is contained in $\mathcal K=\sigma(\text{all data except }Z_{i,k})$, hence so is $\mathcal
H_{i,k}$ (write $A=\bigcup_nA\cap\{L\le n\}$ on $\{L<\infty\}$), and $\Pi_L$ is $\mathcal K$-measurable. $Z_{i,k}$ is
independent of $\mathcal K$ by (P5), for every label $i$, since the tool times of all sessions are i.i.d.\ with the law
of $Z$.
\end{proof}

For a follow-up $r=(i,k+1)$ as in Lemma~\ref{A:ST-A1}, let $\bar e_j$ be a bound $\bar e_j\ge e_q$ for every request $q$
of $j$ sent before $S$ (for example $\Emax$), $\mathrm{Alive}(L)$ the sessions $j\ne i$ present at $L$,
$\widehat{\mathrm{Alive}}(L)$ any superset of it, and $\mathrm{New}(L,S)$ the sessions arriving in $(L,S)$.

\begin{lemma}[Hit certificate from the previous completion\twin{D:ST-A2c}]\label{D:ST-A2c}
In \modelK{}, either mode, any server obeying Definition~\ref{A:modelK}, on every path on which no Poisson epoch falls at
the time of $L$ or of $S$ (almost surely): if
\[\textstyle H(L)+\sum_{j\in\mathrm{New}(L,S)}\bar e_j+s_i\le\poolM,\]
where $H(L)=\sum_{j\in\widehat{\mathrm{Alive}}(L)}\bar e_j$,
then $r$ hits.
\end{lemma}
\begin{proof}
With $J$, $q_j^*$ and $D^+$ as in Lemma~\ref{A:ST-A1}: every $j\in J$ sent a request before $S$ that is not completed
before $L$. If it was sent before $L$, $j$ is present at $L$; if in $(L,S)$, $j$ is present at $L$ or arrives in
$(L,S)$. So $J\subseteq\widehat{\mathrm{Alive}}(L)\cup\mathrm{New}(L,S)$ and $e_{q_j^*}\le\bar e_j$, whence
$D^+\le H(L)+\sum_{\mathrm{New}(L,S)}\bar e_j$; apply Lemma~\ref{A:ST-A1a}.
\end{proof}

\paragraph{The fixed-rate work bound.} \ModelK{} (Definition~\ref{A:modelK}), either retention mode, with a server
that obeys the two-sided fixed rate (W$_\mu$): $\mulo\le\sigma(t)\le\muhi$ at every $t$ at which a request runs, and
$\sigma(t)\le\muhi$ always. Every cost and every rate is divided by $\muhi$, as in
Lemma~\ref{A:UI-Lem0p}; with the lower bound this is the normalization of the fixed-rate case. So $\sigma(t)\le1$ at every $t$, and $\sigma(t)\ge\mu$ at every $t$ at which some request runs,
where $\mu=\mulo/\muhi\in(0,1]$. All costs below, and the works $w\le c^m_k$ of (C), are the normalized ones.
$\mathrm{Busy}(t)$ is the measure of $\{u\in[0,t]:\text{some request runs}\}$. $V^m(a)$ is the
miss-valued remaining work of the sessions present at $a$: the owed work of the running requests, plus $c^m_k$ for every
waiting or unsent turn. $A^m(a,b]$ is the miss-valued work $\sum_{k\le T_j}c^m_k$ of the sessions arriving in $(a,b]$.

\begin{lemma}[Work and busy time in the fixed-rate case\twin{A:T1-StepL0}]\label{A:T1-StepL0}
In this setting:
\begin{enumerate}[label=(\alph*), ref=\thetheorem(\alph*), leftmargin=*, itemsep=1pt]
\item\label{A:T1-StepL0a} pathwise, $\mu\big(\mathrm{Busy}(b)-\mathrm{Busy}(a)\big)\le V^m(a)+A^m(a,b]$ for
$0\le a\le b$;
\item\label{A:T1-StepL0b} under (I), pathwise on locally finite paths, the set of instants at which some request waits
and none runs is countable.
\end{enumerate}
\end{lemma}
\begin{proof}
(a) The service delivered in $[a,b]$ is at least $\mu$ times the busy measure there ($\sigma\ge\mu$ while a request
runs). Every unit goes to a turn of a session present at $a$ or arriving in $(a,b]$, and each turn receives in total at
most its work $w\le c^m_k$ (a request running at $a$ at most its owed work); so the service is at most
$V^m(a)+A^m(a,b]$.

(b) If none runs, the reservations are 0, every idle item can be evicted, and the head has $e\le\Emax\le\poolM$, so it
is admissible. By (I) it is admitted at the same time, so a state in which some request waits and none runs is current
only at event times, and there are finitely many events in bounded time (local finiteness, Lemma~\ref{A:LL-FactLF}).
\end{proof}

\subsection{The count}\label{appC1:count}

Fix a path of a member of $\mathfrak X_n$, either mode, any server; (H1), (H2) are not needed for the count. Let
$r=(i,k+1)$ be a follow-up whose previous turn $(i,k)$ completes at an event $L$, sent at an event $S$ (so $L$ precedes
$S$). Let $J$ be the set of the hit rule: the sessions $j\ne i$ with a request $q$ sent before $r$ that is not completed
before $L$. Let $\mathrm{Act}(L)$ be the sessions active in the event state just after $L$, and $\mathrm{Act}(S^-)$ those
active in the event state just before $S$; $\mathrm{Adm}(L,S)$ the sessions gate-admitted at an event strictly between
$L$ and $S$; and $\mathrm{End}(L,S)$ the sessions whose final turn completes at an event strictly between $L$ and $S$.
``Before'' and ``between'' refer to the event order. The four sets are finite: $\lvert\mathrm{Act}\rvert\le n$
(Lemma~\ref{C:G1-Lem12}(a)), and $L$, $S$ have finite event indices. Three facts follow from
Definition~\ref{C:G1-Def11}. (F1) The active set changes only at gate admissions (a queued session joins; each session is
admitted at most once) and at completions of final turns (the session leaves and never returns). (F2) A session sends
only while active: turn 1 at its gate admission, a follow-up at the end of a tool call, which only an active session
has. (F3) $L$ is the completion of a non-final turn of $i$ (since $r$ exists, $k<T_i$); $S$ is a send, hence neither a
gate admission nor a completion.

\begin{lemma}[The count\qstatus{T31}{; }{}\twin{C:G1-Lem31}]\label{C:G1-Lem31}
In this setting:
(i) $i\in\mathrm{Act}(L)$.
(ii) $J\subseteq(\mathrm{Act}(L)\setminus\{i\})\cup\mathrm{Adm}(L,S)$.
(iii) $\mathrm{Act}(L)\cap\mathrm{Adm}(L,S)=\emptyset$, $\mathrm{End}(L,S)\subseteq\mathrm{Act}(L)\cup\mathrm{Adm}(L,S)$,
and $\mathrm{Act}(S^-)=\big(\mathrm{Act}(L)\cup\mathrm{Adm}(L,S)\big)\setminus\mathrm{End}(L,S)$.
(iv) $\lvert\mathrm{Act}(L)\rvert+\lvert\mathrm{Adm}(L,S)\rvert-\lvert\mathrm{End}(L,S)\rvert=\lvert\mathrm{Act}(S^-)\rvert
\le n$.
(v) $\lvert J\rvert\le n-1+\lvert\mathrm{End}(L,S)\rvert$.
\end{lemma}

\begin{proof}
(i) Before $L$, $i$ had the outstanding request $(i,k)$, so it was active (F2). $L$ is not its final completion (F3), and
only its final completion removes it from the active set (F1).

(ii) Let $j\in J$, and let $q$ be a request of $j$ sent at an event before $S$ that is not completed before $L$ (its
completion, if any, comes after $L$). $q$ is not sent at $L$ (F3). \emph{Case 1: $q$ is sent before $L$.} By (F2) $j$ is
active at that send, so $j$ became active at an event before $L$ or is initially active. Its final turn does not complete
at or before $L$: the final turn is $q$ or a later turn of $j$, which is sent only after $q$ completes; $q$ is not
completed before $L$; and $L$ is a completion of $i\ne j$. By (F1), $j\in\mathrm{Act}(L)\setminus\{i\}$. \emph{Case 2:
$q$ is sent at an event in $(L,S)$.} By (F2) $j$ is active in the event state just after that send. If
$j\notin\mathrm{Act}(L)$, then $j$ became active at an event after $L$ and not after the send of $q$; by (F1) that event
is the gate admission of $j$ (it is the send of $q$ itself if $q$ is turn 1). It lies in $(L,S)$, so
$j\in\mathrm{Adm}(L,S)$.

(iii) \emph{Disjointness.} A session of $\mathrm{Act}(L)$ was admitted at an event before $L$ or is initially active; each
session is admitted at most once (F1), so it is not admitted in $(L,S)$. \emph{Ends.} A session whose final turn
completes at an event $\epsilon\in(L,S)$ is active just before $\epsilon$; by (F1) it was active just after $L$ or was
admitted at an event in $(L,\epsilon)$. \emph{The identity.} ``$\subseteq$'': a session active just before $S$ was active
just after $L$ or became active, at a gate admission, at an event in $(L,S)$ (F1); and it has not ended at an event in
$(L,S)$, because sessions that end never return. ``$\supseteq$'': a session of $\mathrm{Act}(L)\cup\mathrm{Adm}(L,S)$ stays
active from just after $L$, or from its admission, until its final completion (F1), which, if it exists, comes after $L$
or after the admission; if it is not at an event in $(L,S)$, it comes after $S$ ($S$ is not a completion, F3), so the
session is active just before $S$.

(iv) By (iii), $\mathrm{Act}(S^-)$ is the disjoint union $\mathrm{Act}(L)\sqcup\mathrm{Adm}(L,S)$ minus its subset
$\mathrm{End}(L,S)$; this gives the identity, and $\lvert\mathrm{Act}(S^-)\rvert\le n$ by Lemma~\ref{C:G1-Lem12}(a).

(v) By (ii) and (i), $\lvert J\rvert\le\lvert\mathrm{Act}(L)\rvert-1+\lvert\mathrm{Adm}(L,S)\rvert$, which by (iv) is at
most $n-1+\lvert\mathrm{End}(L,S)\rvert$.
\end{proof}

\begin{corollary}[The hit certificate of the count\qstatus{T31}{; }{}\twin{C:G1-Cor32}]\label{C:G1-Cor32}
In this setting, with (H1), (H2) and the model's hit rule (no miss-replacement rule), let $s_i=x_{i,k}$ be the own size of
$r$ and $D^+=\sum_{j\in J}e_{q^*_j}$, where $q^*_j$ is the latest request of $j$ sent before $S$. Then
$D^+\le(n-1+\lvert\mathrm{End}(L,S)\rvert)\Emax$, so $(n-1+\lvert\mathrm{End}(L,S)\rvert)\Emax+s_i\le\poolM$ implies that $r$
hits. In particular, if $(n+g)\Emax\le\poolM$ for an integer $g\ge0$, then $r$ misses only if more than $g$ sessions end
during its tool call, that is, only if $\lvert\mathrm{End}(L,S)\rvert>g$.
\end{corollary}

\begin{proof}
Each $e_{q^*_j}\le\Emax$ by (H1), so $D^+\le\lvert J\rvert\Emax$, and Lemma~\ref{C:G1-Lem31}(v) gives the bound. Then
$D^++s_i\le\poolM$, and the hit rule (Lemma~\ref{A:ST-A1a}, which holds in $\mathfrak X_n$ for any server with the
model's hit rule, either mode, by Proposition~\ref{C:G1-Prop}(c)) gives a hit. With $s_i\le\Emax$ and
$\lvert\mathrm{End}(L,S)\rvert\le g$, $(n-1+\lvert\mathrm{End}(L,S)\rvert)\Emax+s_i\le(n+g)\Emax\le\poolM$.
\end{proof}

The hit certificate is false for a member with a miss-replacement rule: the rule ``every follow-up misses'' makes misses
with no session ends (Remark~\ref{C:G1-Rem33}). The count itself holds for any member.

\subsection{The cap theorem}\label{appC1:t3s}

\paragraph{Notation.} Costs and rates are normalized by the upper rate bound (App.~\ref{app:model},
\ref{A:UI-Lem0p}), so that the total rate is at most 1, and $\mu=\mulo/\muhi\in(0,1]$ is the lower rate bound while a
request runs. $G_k=P(T\ge k)$; $c_{\min}=\min_kc^h_k$; $\Wmax=\sum_{k\le K}c^m_k$; $W_h=E[c^m_1+\sum_{2\le k\le T}c^h_k]$
(the all-hit work of a session); $W_m=\sum_kG_kc^m_k=1/\lmiss$; $\Delta_k=c^m_k-c^h_k$ for $k\ge2$,
$\Delta_{\max}=\max_k\Delta_k$; $D=E[T-1]\,\bar z$ (a session's mean total tool time). Then
$W_m-W_h=\sum_{k\ge2}G_k\Delta_k$. A session is \emph{in a tool call} at $u$ if it is between a non-final completion and
the send of its next turn. $\Omega_Q$ is the event that for some rational $t_1$ the admission queue is non-empty at every
$u\ge t_1$. $\mathrm{Busy}(t)$ is the measure of $\{u\le t:\text{some request runs}\}$ and $\mathrm{Idle}_{\rm cap}(t)$ the
measure of the cap-idle instants in $[0,t]$. $N(t)$ is the number of Poisson epochs in $(0,t]$, so the fresh labels
arrived by $t$ are $1,\dots,N(t)$. \emph{Stability in the weak sense} means: almost surely the admission queue
is empty at arbitrarily large times, that is, $P(\Omega_Q)=0$. No stationary law or tightness is proved.

\paragraph{The window functional.} Let $R_1,\dots,R_{n-1}$ be i.i.d.\ $\mathrm{Exp}(\bar z)$ and
$F(x)=\#\{l:R_l<x\}$. Put
\begin{equation}\label{appC1:beta}
\begin{gathered}
m^*=\min\{m\ge1:\ F(mc_{\min})\le m-1\}\in\{1,\dots,n\},\\
\beta_n=E[m^*]\quad(\beta_1=1).
\end{gathered}
\end{equation}
$\beta_n$ is a count (dimensionless).

\paragraph{Hypotheses (of Theorem~\ref{C:T3S}).}
(H1), (H2) of \modelK; $K<\infty$; any pool $\poolM\ge\Emax$; keep or free mode.
($\bar X$): deterministic bounds $\bar x_k$ with $x_{j,k}\le\bar x_k\le\Emax$ for every fresh session $j$ and every
$k<K$ (always true with $\bar x_k=\Emax$; in the calibrated model the sizes are deterministic and $\bar x_k=e_k$).
(W$_\mu$), normalized: non-anticipating rates, total rate $\sigma\le1$ always and $\sigma\ge\mu$ while some request runs
(unit rate, (W), is the case $\mu=1$). (I) of Definition~\ref{C:G1-Def11}(f) and the gate rule (G). (P) with exponential tool times
$Z\sim\mathrm{Exp}(\bar z)$ for all sessions, initial residuals included; Poisson($\lambda$) fresh arrivals with i.i.d.\
turn counts $T$; (P5). A finite deterministic initial state with $n(0)\le n$ active sessions and $N_0<\infty$ initial
sessions in all, active or queued; $B<\infty$ burst sessions at deterministic times. The model's hit rule. For
$1\le k\le K-1$ put
\begin{equation}\label{appC1:gamma}
\begin{gathered}
\gamma_k=\Big\lfloor\frac{\poolM-\bar x_k}{\Emax}\Big\rfloor-(n-1),\\
f_k=\begin{cases}\Delta_{k+1}/(\gamma_k+1)&\gamma_k\ge0,\\+\infty&\gamma_k<0.\end{cases}
\end{gathered}
\end{equation}
$\gamma_k$ is the number of session ends that the follow-up $(\cdot,k+1)$ tolerates (Lemma~\ref{C:T3-LemS1}); $f_k$ is
its miss work per tolerated end. For a threshold $w\ge0$ put
\begin{equation}\label{appC1:Wprime}
\begin{gathered}
K_w=\{1\le k\le K-1:\ f_k>w\},\\
W'_n(w)=W_h+w\,(n-1)+\sum_{k\in K_w}G_{k+1}\Delta_{k+1}.
\end{gathered}
\end{equation}
A cap $n$ \emph{certifies at least one hit} if $\gamma_k\ge0$ for some $k$ (in the calibrated model, where $\bar x_k$ increases in
$k$, this is $n\le\lfloor(\poolM-\bar x_1)/\Emax\rfloor+1$).

\begin{theorem}[Session cap: stability in the weak sense\qstatus{T3SA}{; }{}\twin{C:T3S}]\label{C:T3S}\label{thm:cap}
In the gated model $\mathfrak X_n$ with session cap $n$ (a FCFS gate that admits at once when a slot is free and is told
when a session ends: each session holds one of the $n$ slots from its gate admission until its final turn completes,
and that completion frees the slot), under the hypotheses above, fix $n\ge1$ and $w\ge0$ and put
\[
\lambda_S(n,w)=\Big(\frac{W'_n(w)}{\mu}+\frac{D}{n\,\beta_n}\Big)^{-1}.
\]
If $\lambda<\lambda_S(n,w)$, then almost surely the admission queue is empty at arbitrarily large times (stability in the
weak sense).
\end{theorem}

\begin{lemma}[Slack counted in session ends\twin{C:T3-LemS1}]\label{C:T3-LemS1}
In $\mathfrak X_n$, either mode, any server with the model's hit rule, (H1), (H2). Let $r=(i,k+1)$ be a follow-up whose
previous turn completes at an event $L$, sent at $S$, with own size $s_i=x_{i,k}$. If
$(n-1+\lvert\mathrm{End}(L,S)\rvert)\Emax+s_i\le\poolM$, then $r$ hits. Under ($\bar X$), for a fresh session $i$: if
$\lvert\mathrm{End}(L,S)\rvert\le\gamma_k$ then $r$ hits; so a miss of $r$ implies $\gamma_k<0$ or
$\lvert\mathrm{End}(L,S)\rvert\ge\gamma_k+1$.
\end{lemma}

\begin{proof}
The first sentence is Corollary~\ref{C:G1-Cor32}. A queued session has sent nothing, so it is not in $J$. For the second
sentence: $s_i=x_{i,k}\le\bar x_k$, and $\lvert\mathrm{End}\rvert\le\gamma_k$ with $\lvert\mathrm{End}\rvert$ an integer gives
$(n-1+\lvert\mathrm{End}\rvert)\Emax\le\lfloor(\poolM-\bar x_k)/\Emax\rfloor\Emax\le\poolM-\bar x_k$.
\end{proof}

For $t\ge0$ let $\mathcal R(t)$ be the follow-ups of fresh sessions sent at times $\le t$, $\mathrm{Miss}(t)\subseteq
\mathcal R(t)$ those that miss, and $E(t)$ the number of sessions whose final turn completes at a time $\le t$. For
$r=(j,k+1)$ write $k_r=k$, $\Delta_r=\Delta_{k+1}$, $f_r=f_k$.

\begin{lemma}[Pathwise miss-work bound\twin{C:T3-LemS2}]\label{C:T3-LemS2}
In $\mathfrak X_n$, either mode, any server with the model's hit rule, (H1), (H2), ($\bar X$). On every path, for every
$t$ and every $w\ge0$,
\[
\sum_{r\in\mathrm{Miss}(t)}\Delta_r\ \le\ w\,(n-1)\,E(t)\ +\sum_{r\in\mathcal R(t):\ k_r\in K_w}\Delta_r .
\]
\end{lemma}

\begin{proof}
Split $\mathrm{Miss}(t)$ by $f_r>w$ (then $k_r\in K_w$; bound $\Delta_r\mathbf 1\{\text{miss}\}\le\Delta_r$) and $f_r\le w$.
In the second case $f_r<\infty$, so $\gamma_{k_r}\ge0$, and by Lemma~\ref{C:T3-LemS1} a miss gives
$\lvert\mathrm{End}(L_r,S_r)\rvert\ge\gamma_{k_r}+1$, hence $\Delta_r=f_r(\gamma_{k_r}+1)\le w\,\lvert\mathrm{End}(L_r,S_r)\rvert$.
So
\[
\sum_{r\in\mathrm{Miss}(t),\,f_r\le w}\Delta_r\le w\sum_{r\in\mathcal R(t)}\lvert\mathrm{End}(L_r,S_r)\rvert=w\,P_t,
\]
where $P_t$ is the number of pairs $(r,\epsilon)$ with $r\in\mathcal R(t)$ and $\epsilon$ an end event strictly between
$L_r$ and $S_r$.
Count the pairs by $\epsilon$. Every such $\epsilon$ precedes $S_r$, so it is at a time $\le t$; there are at most $E(t)$
of them. For a fixed end event $\epsilon$, the follow-ups $r$ with $L_r<\epsilon<S_r$ belong to sessions in a tool call
in the event state just before $\epsilon$, one $r$ per session (a session has at most one tool call in progress). Just
before $\epsilon$ at most $n$ sessions are active and one of them, the session that ends at $\epsilon$, has an outstanding
request; so at most $n-1$ are in a tool call. Hence the number of pairs is at most $(n-1)E(t)$.
\end{proof}

No tool-time law is used here: only the total over all tool calls is bounded, by $n-1$ per end.

\begin{lemma}[Cap-idle intervals and busy windows\twin{C:T3-LemS3}]\label{C:T3-LemS3}
In $\mathfrak X_n$, any server with $\sigma\le1$, either mode.
(a) The cap-idle instants form a locally finite union of disjoint intervals $[u_i,v_i)$, $i=1,2,\dots$, where $u_i$ is 0
or the time of a completion of a non-final turn, and $v_i$ is the time of the first end, after $u_i$, of one of the $n$
tool calls in progress at $u_i$. Put $\ell_i=v_i-u_i$; $u_i$ and $v_i$ are stopping times ($=\infty$ if there are fewer
than $i$ intervals).
(b) $u_{i+1}\ge v_i+c_{\min}$, hence $v_{i+1}\ge v_i+c_{\min}$, on $\{v_i<\infty\}$.
(c) (Busy-window bound.) Suppose $v_i<\infty$, exactly one tool call ends at $v_i$, and let $\Lambda_i$ be the $n-1$ tool calls
in progress at $v_i$ (those of the other active sessions), with residuals $R_{i,l}=\Gamma_l-v_i$, where $\Gamma_l$ is the
end of the tool call $l$, and $F_i(x)=\#\{l\in\Lambda_i:R_{i,l}<x\}$. Let $m^*_i=\min\{m\ge1:F_i(mc_{\min})\le m-1\}$. If
$u_{i+1}<\infty$, the number $N_i$ of follow-ups sent in the \emph{busy window} $[v_i,u_{i+1})$ satisfies $N_i\ge m^*_i$.
\end{lemma}

\begin{proof}
(a) The state changes only at events. Entering the cap-idle set needs an event after which $n$ sessions are active and
none has an outstanding request. An arrival changes neither (the session joins the queue; if the cap is not full, the
next event is its gate admission, at which it sends turn 1). A send or a gate admission creates an outstanding request.
A final completion leaves $n-1$ active; it is followed either by nothing (empty queue: fewer than $n$ active) or by the
gate admission of the head, whose turn 1 is then outstanding. So the cap-idle set is entered only at time 0 or at a
non-final completion. Inside it no request is outstanding, so the server has no candidate event, no admission can occur
(the cap is full), and arrivals only join the queue; the only events that change the active set or the outstanding set
are the ends of the $n$ tool calls in progress, and the first of them is a send, which ends the interval. The $u_i$, $v_i$
are hitting times of sets of event states by a right-continuous, piecewise-constant, adapted process with locally finitely
many jumps, hence stopping times (the paragraph \emph{Null sets} of App.~\ref{A:sec-model}, read in $\mathfrak X_n$ through
Proposition~\ref{C:G1-Prop}(a); in full: the proof of Proposition~\ref{C:G1-Prop}, ``Also used'').
(b) At $v_i$ a follow-up $q$ is sent, with work $w_q\ge c_{\min}$. It receives service at rate $\le\sigma\le1$, so it
completes at a time $\ge v_i+c_{\min}$, and no instant before its completion is cap-idle.
(c) Just before $v_i$ no request is outstanding, and at $u_{i+1}$ none is. So the requests that receive service in
$[v_i,u_{i+1})$ are exactly those sent in $[v_i,u_{i+1})$, and each receives its whole work there. With $\sigma\le1$ the
total service in the window is at most its length $b_i=u_{i+1}-v_i$, so
\[
b_i\ \ge\sum_{q\text{ sent in }[v_i,u_{i+1})}w_q\ \ge\ c_{\min}\,N_i
\]
(the sum also contains the turns 1 of sessions admitted in the window; dropping them weakens the inequality).
The request
sent at $v_i$ is a follow-up. Each tool call of $\Lambda_i$ that ends in $(v_i,u_{i+1})$ is the send of a follow-up in the
window, distinct from the one at $v_i$ and from each other. So $N_i\ge1+F_i(b_i)$. If $N_i=m$, then $b_i\ge mc_{\min}$ and,
$F_i$ being non-decreasing, $F_i(mc_{\min})\le F_i(b_i)\le m-1$; so $m$ belongs to the set whose minimum is $m^*_i$, and
$N_i\ge m^*_i$.
\end{proof}

The busy-window bound uses only $\sigma\le1$ and $w_q\ge c_{\min}$; not the pool, the hit rule, (I) or the queue.

Let $\mathrm{FU}(t)$ be the number of follow-ups (of any session) sent at times $\le t$.

\begin{lemma}[The idle bound\twin{C:T3-LemS4}]\label{C:T3-LemS4}
In $\mathfrak X_n$, either mode, any pool, $\sigma\le1$, (P) with $Z\sim\mathrm{Exp}(\bar z)$ for all tool times, (P5),
a finite initial state, finitely many bursts. Almost surely
\[
\limsup_{t\to\infty}\frac{\mathrm{Idle}_{\rm cap}(t)}{t}\ \le\ \lambda\,\frac{D}{n\beta_n}.
\]
\end{lemma}

\begin{proof}
\emph{Lengths of the idle intervals.} At $u_i$ the $n$ tool calls in progress, listed by (label, $k$), are
$\mathcal F_{u_i}$-measurable indices in progress at $u_i$. By the memoryless-residual lemma at the stopping time $u_i$ with its remark on random
lists (Proposition~\ref{C:G1-Prop}(d)), on $\{u_i<\infty\}$ their residuals are, given $\mathcal F_{u_i}$, i.i.d.\
$\mathrm{Exp}(\bar z)$; $\ell_i$ is their minimum, so $\ell_i$ is exponential with mean $\bar z/n$ given
$\mathcal F_{u_i}$, and almost surely the minimum is attained by exactly one of them. Put
$d_i=(\ell_i-\bar z/n)\mathbf 1\{u_i<\infty\}$: $d_i$ is $\mathcal F_{u_{i+1}}$-measurable,
$E[d_i\mid\mathcal F_{u_i}]=0$ and $E[d_i^2\mid\mathcal F_{u_i}]\le(\bar z/n)^2$. So $\sum_{i\le k}d_i/i$ is an
$L^2$-bounded martingale and converges almost surely \citep[see][Ch.~12]{williams1991probability}, and
$k^{-1}\sum_{i\le k}d_i\to0$ almost surely by Kronecker's lemma \citep[see][Ch.~12]{williams1991probability}.

\emph{The window counts.} On $\{v_i<\infty\}$ let $\Lambda_i$ be the list, by (label, $k$), of the tool calls in progress
at $v_i$ of active sessions. Almost surely on $\{v_i<\infty\}$ it has exactly $n-1$ entries (the $n$ tool calls at $u_i$
minus the one that ended at $v_i$; nothing else changes the active set in $[u_i,v_i]$, and no completion can occur at
$v_i$). On the null event where it has another length, replace it by the $n-1$ indices $(N(v_i)+l,1)$, $l\le n-1$, of
fresh labels not yet arrived; this changes nothing below off a null set. $\Lambda_i$ is a list of
$\mathcal F_{v_i}$-measurable distinct indices of tool calls not ended at $v_i$, so by the memoryless-residual lemma at
the stopping time $v_i$
the residuals $(R_{i,l})_l$ are, given $\mathcal F_{v_i}$ on $\{v_i<\infty\}$, i.i.d.\ $\mathrm{Exp}(\bar z)$. $m^*_i$ is the
same function of them as $m^*$ of $(R_l)$ in \eqref{appC1:beta}. Hence $E[m^*_i\mid\mathcal F_{v_i}]=\beta_n$ on
$\{v_i<\infty\}$. \emph{Measurability.} $m^*_i\le n$ is a function of the indicators
$\mathbf 1\{\Gamma_l<v_i+mc_{\min}\}$, $l\in\Lambda_i$, $m\le n$. With $\theta_i=v_i+nc_{\min}$ (a stopping time), each
$\{\Gamma_l<v_i+mc_{\min}\}\cap\{v_i<\infty\}$ lies in $\mathcal F_{\theta_i}$ ($\Gamma_l$, the time of a send of a listed
session, is a stopping time; decompose over the countably many values of the index as in Step~2 of the proof of
Lemma~\ref{D:T1-LemR}), so
$m^*_i\mathbf 1\{v_i<\infty\}$ is $\mathcal F_{\theta_i}$-measurable. By Lemma~\ref{C:T3-LemS3}(b), $\theta_i\le v_{i+n}$
everywhere, so $\mathcal F_{\theta_i}\subseteq\mathcal F_{v_{i+n}}$. \emph{Strong law.} Put
$\delta_i=(m^*_i-\beta_n)\mathbf 1\{v_i<\infty\}$, $\lvert \delta_i\rvert\le n$. Fix a residue $\rho\in\{1,\dots,n\}$ and
$\mathcal G^\rho_j=\mathcal F_{v_{\rho+nj}}$, $j\ge0$. Then $\delta_{\rho+nj}$ is $\mathcal G^\rho_{j+1}$-measurable and
$E[\delta_{\rho+nj}\mid\mathcal G^\rho_j]=0$; so $\sum_j\delta_{\rho+nj}/(j+1)$ is an $L^2$-bounded
$(\mathcal G^\rho_{j+1})$-martingale, converges almost surely, and by Kronecker's lemma $J^{-1}\sum_{j<J}\delta_{\rho+nj}\to0$
almost surely. Summing the $n$ residues, $k^{-1}\sum_{i\le k}\delta_i\to0$ almost surely.

\emph{Counting.} Let $\kappa(t)$ be the number of cap-idle intervals with $u_i\le t$. On $\{\kappa(t)\to\infty\}$ every
$v_i$ is finite. For $i\le\kappa(t)-1$ the windows $[v_i,u_{i+1})$ lie in $[0,t)$ and are disjoint, so by
Lemma~\ref{C:T3-LemS3}(c)
\[
\sum_{i=1}^{\kappa(t)-1}m^*_i\ \le\ \mathrm{FU}(t)\ \le\ (N_0+B)K+\sum_{j\le N(t)}(T_j-1),
\]
where $N_0$, not $n(0)$, appears because queued initial sessions also send follow-ups once admitted; the term is a finite
constant. By the strong law for $N(t)/t\to\lambda$ and for the i.i.d.\ $T_j$ (independent of the epochs, (P5)), the
right side divided by $t$ has $\limsup\le\lambda E[T-1]$; the left side is $(\kappa(t)-1)(\beta_n+o(1))$. So
$\limsup_t\kappa(t)/t\le\lambda E[T-1]/\beta_n$. Finally
$\mathrm{Idle}_{\rm cap}(t)\le\sum_{i\le\kappa(t)}\ell_i=\kappa(t)(\bar z/n+o(1))$, which gives the claim on
$\{\kappa(t)\to\infty\}$. On its complement there are finitely many cap-idle intervals, each almost surely of finite
length, so $\mathrm{Idle}_{\rm cap}(t)$ is bounded and the ratio tends to 0.
\end{proof}

One idle period is counted per busy window, and a window holds on average at least $\beta_n$ follow-ups. Since
$\beta_n\ge1$, Lemma~\ref{C:T3-LemS4} implies the idle bound $\lambda D/n$.

\begin{proof}[Proof of Theorem~\ref{C:T3S}]
\emph{Step 1 (work).} For a fresh label $j$ put
\[
\hat W_j=c^m_1+\sum_{k=2}^{T_j}c^h_k+\sum_{k\in K_w,\ k<T_j}\Delta_{k+1}.
\]
The $\hat W_j$ are functions of $T_j$ alone, i.i.d., independent of the Poisson epochs ((P), (P5)), with
$E\hat W_j=W_h+\sum_{k\in K_w}G_{k+1}\Delta_{k+1}$. Let $V^m(0)$ be the miss-valued remaining work of the initial
sessions, queued ones included. Every request that receives service by $t$ is sent by $t$ and receives at most its work.
The work of a fresh session's requests sent by $t$ is at most its all-hit work plus $\Delta_r$ for each of its follow-ups
that misses. So, with Lemma~\ref{C:T3-LemS2},
\begin{equation}\label{appC1:workbound}
\begin{aligned}
&\text{(service in }[0,t])\\
&\quad\le V^m(0)+B\Wmax+\sum_{j\le N(t)}\Big(c^m_1+\sum_{k=2}^{T_j}c^h_k\Big)\\
&\qquad+\sum_{r\in\mathrm{Miss}(t)}\Delta_r\\
&\quad\le V^m(0)+B\Wmax+w(n-1)\big(N_0+B+N(t)\big)\\
&\qquad+\sum_{j\le N(t)}\hat W_j ,
\end{aligned}
\end{equation}
using $E(t)\le N_0+B+N(t)$ (every session that ends is an initial session, active or queued, a burst session or a fresh
one, and each ends at most once) and $\sum_{r\in\mathcal R(t),k_r\in K_w}\Delta_r\le\sum_{j\le N(t)}\sum_{k\in K_w,k<T_j}
\Delta_{k+1}$.
Since $\sigma\ge\mu$ at every instant at which a request runs ((W$_\mu$), normalized), the service delivered in $[0,t]$
is at least $\mu\,\mathrm{Busy}(t)$; with \eqref{appC1:workbound} and the strong law, almost surely,
\begin{equation}\label{appC1:busy}
\limsup_t\frac{\mathrm{Busy}(t)}{t}\ \le\ \frac{\lambda\,W'_n(w)}{\mu}.
\end{equation}

\emph{Step 2 (saturation forces cap-idle time).} On $\Omega_Q$, $n$ sessions are active in $X(u)$ at every $u\ge t_1$
(Lemma~\ref{C:G1-Lem12}(b)). Let $u\ge t_1$ be an instant at which no request runs. Outside the countable set of
Lemma~\ref{A:T1-StepL0b} (instants at which some request waits and none runs; Proposition~\ref{C:G1-Prop}(e), which uses (I)), no
request is outstanding at $u$; then all $n$ active sessions are in tool calls and $u$ is cap-idle. Hence on $\Omega_Q$,
for $t\ge t_1$, $t-t_1-\mathrm{Idle}_{\rm cap}(t)\le\mathrm{Busy}(t)$.

\emph{Step 3 (conclusion).} Divide by $t$ and let $t\to\infty$. By \eqref{appC1:busy} and Lemma~\ref{C:T3-LemS4}, almost
surely on $\Omega_Q$,
\[
1\ \le\ \lambda\Big(\frac{W'_n(w)}{\mu}+\frac{D}{n\beta_n}\Big)=\frac{\lambda}{\lambda_S(n,w)} .
\]
If $\lambda<\lambda_S(n,w)$ this is false, so $P(\Omega_Q)=0$.
\end{proof}

\paragraph{What is used where in the proof of Theorem~\ref{C:T3S}.} Exponential tool times: only Lemma~\ref{C:T3-LemS4}. (I): only Lemma~\ref{A:T1-StepL0b}, in Step~2.
(H1), (H2), ($\bar X$), the pool and the hit rule: only Lemmas~\ref{C:T3-LemS1} and \ref{C:T3-LemS2}. Keep or free mode:
nowhere. (W$_\mu$): $\sigma\le1$ in Lemmas~\ref{C:T3-LemS3} and \ref{C:T3-LemS4}; $\sigma\ge\mu$ while busy in Step~1.
Proposition~\ref{C:G1-Prop}: the hit rule (Lemma~\ref{A:ST-A1a}) in Lemma~\ref{C:T3-LemS1} (through Corollary~\ref{C:G1-Cor32}),
the memoryless-residual lemma in Lemma~\ref{C:T3-LemS4}, Lemma~\ref{A:T1-StepL0b} in Step~2; Lemma~\ref{C:G1-Lem12} throughout. Steps~1 and~2 and
Lemmas~\ref{C:T3-LemS1} to \ref{C:T3-LemS3} use no tool-time law.

\subsection{The calibrated model}\label{appC1:proxy}

\paragraph{The calibrated model.} The calibrated model is a calibration of \modelK, not an engine measurement:
$T=\min(\mathrm{Geometric}(1/15),60)$, so $E[T-1]=13.761$ and $P(T=60)=(14/15)^{59}=0.017067$; the prompt of turn $k$
has $2000+650(k-1)$ tokens and 100 tokens are decoded; the reservation is $e_k=x_k=2100+650(k-1)$ tokens, so
$\Emax=40{,}450$ tokens; $Z\sim\mathrm{Exp}(5\text{ s})$; 551 tokens are uncached on a hit and the whole prompt on a
miss. \ModelK{} has one server, and an engine batches, so the costs are set to $c_k=a+b\,u_k$ ($u_k$ the uncached tokens)
with $(a,b)$ fitted so that $W_m=1/\lref$ and $W_h=1/\mu_{\max}$, for two rates measured in the calibration: the
calibration's rate $\lref=0.071534$ sessions/s (all-miss) and the closed-loop maximum $\mu_{\max}=0.233332$ sessions/s
(all-hit). This gives $a=0.24693$ s, $b=66.877\ \mu$s/token,
$W_m=13.9794$ s, $W_h=4.2857$ s, $c_{\min}=0.28378$ s, $D=68.805$ s, $\Delta_2=0.1404$ s and
$\Delta_{60}=\Delta_{\max}=2.6616$ s. In the calibrated model $\lmiss=\lref$, and every number below is for the unit-rate server
((W), $\mu=1$).

The certificate of App.~\ref{appS:sec}, which Sec.~\ref{sec:cap} quotes, is sharper than that of
Theorem~\ref{C:T3S} at every pool (Tables~\ref{appS:tab-cells} and~\ref{appS:tab-caps}). Theorem~\ref{C:T3S}'s best
certified rates at the four pools, with their caps, are the row Theorem~\ref{C:T3S} of Table~\ref{appS:tab-cells} (this
method certifies no rate above \lref{} at 150{,}000 and 300{,}000 tokens for any count cap:
Table~\ref{appC1:tab} gives its best cap at each pool); its certificates at 600{,}000
and 955{,}757 tokens need exponential tool times, which Theorem~\ref{C:T3S} assumes for every cap.
The certified rates in free mode and under processor sharing (Table~\ref{CN:tab}) are in App.~\ref{CN:numbers}. A gate that keeps a token
ledger was tested on the engine at one rate (App.~\ref{app:pgate}).

\paragraph{The engine caps.} The engine tests used the caps \num{CAPSTD} (300{,}000 tokens), \num{CAPH200}
(600{,}000 tokens, on the H200) and \num{CAPOWN} (native pool), at the rates of Table~\ref{tab:outcomes}, and 12 in the
trace-fitted cell; the native-pool cap tests (App.~\ref{app:policies}) used 12 at 955{,}757 tokens,
below its certified rate: no contrast from the start at 1.40, a rescue after a cut to 1.15 (hits back: at least half of follow-ups over the
last 2\,h, in \num{RQRESC}; App.~\ref{app:policies}); the cap-size test (App.~\ref{app:caprule}) used \num{CRNCAP8N},
\num{CRNCAP12N}, \num{CRNCAP21N} and \num{CRNCAP32N} at the native pool and \num{CRSCAP5N}, \num{CRSCAP7N} and
\num{CRSCAP20N} at \num{CRSPOOL} tokens, and the replay \num{TRTNCAP} at 300{,}000 tokens. Unlike the native-pool cap of \num{T3SAN956} of those cap tests, which only held new sessions,
the caps of \num{PZCAPR} and \num{PZCAPRN} switched on inside the trap in the rescue test (R1, R4) also paused sessions
between turns; no result of this appendix covers that gate.
\emph{None of the caps 20, 48, 64, and 12 in the trace-fitted cell and in the replay is certified above \lref{} by
any result of this sub-section or of App.~\ref{app:capproofs}; the rule's caps \num{CSNSTAR300} and \num{CSNSTAR956}
are (Table~\ref{tab:capcert}).} The calibrated model is fitted to the 300{,}000-token A100 cell; it is not a model of the H200
cell, of the trace-fitted workload or of the native-pool cell at high rates, and it says nothing about the trace-fitted cell's
cap.

%% file: sections/lean/unified_appF_ext.tex
\subsection{Path measurability, full-fit corollary, and recursive window constants}\label{C:S-not}
This sub-section prints, in the notation of App.~\ref{app:capproofs}, what that appendix does not: a remark on the convention
for gate admissions; the proof of the path measurability of the gated class, whose statement the paper prints
(Lemma~\ref{C:G1-PathMeas}); remarks on the count (Lemma~\ref{C:G1-Lem31}); the cap theorem when the $n$ largest
contexts fit (Corollary~\ref{C:T3S-cor}); remarks on the cap theorem; and the window
functional $\beta_n$ in closed recursive form, with its values in the calibrated model (Lemma~\ref{C:T3-LemS6}).

\begin{remark}[The same process under the merged convention]\label{C:G1-Rem14}
Let $\mathfrak X_n^{=}$ be the convention in which each gate admission is part of the event that causes it (the final
completion that frees the slot, the arrival that finds a free slot, or the initial state). By
Lemma~\ref{C:G1-Lem12}(d), in $\mathfrak X_n$ the gate admissions come in runs, each right after an arrival, a final
completion or the start, at the same time. A run has length 1, except the run right after event 0, which admits
$\min(n-a_0,q_0)$ sessions ($a_0$ initially active, $q_0$ initially queued): after an arrival or a final completion at
most one gate admission can be due, since (G) failed after the event before it, so before it $n$ sessions were active or
the queue was empty, and the arrival adds one session to the queue, the final completion frees one slot. Call a
history of $\mathfrak X_n$ \emph{run-closed} if (G) fails after its last event. Merging each event with the run that
follows it is a bijection $\Phi$ between the run-closed histories of $\mathfrak X_n$ and the histories of
$\mathfrak X_n^{=}$ that keeps every time and the order of the non-gate events. In $\mathfrak X_n$ the server is
consulted only at run-closed histories, because (G) forces the run. So a server rule $\varsigma$ of $\mathfrak X_n^{=}$
gives the rule $\varsigma\circ\Phi$ of $\mathfrak X_n$, defined wherever the server is consulted, and conversely; with
corresponding rules and the same data, induction over the merged events gives the same event times and the same state
$X(u)$ at every $u\ge0$. Event-indexed objects differ: indices after a gate admission shift, and the record of a final
completion contains the admission only in $\mathfrak X_n^{=}$. The proofs of Lemma~\ref{C:G1-Lem31} and of
Theorem~\ref{C:T3S} use only states $X(u)$, event times, event states followed by non-gate events and the order of
non-gate events, so they hold in either convention.
\end{remark}

Parts (b) and (d) of the proof of Proposition~\ref{C:G1-Prop} use results of App.~\ref{app:model} whose printed
proofs cite its path measurability, Lemma~\ref{A:T1-PathMeas}, which App.~\ref{app:model} states for \modelK{} and the
class $\mathfrak X_0$. It is a property of the construction, and it holds in $\mathfrak X_n$. We state it and read its
proof line by line.

\begin{lemma}[Path measurability in $\mathfrak X_n$: full proof]\label{C:G1-PathMeas-proof}
Let $Y$ be a member of $\mathfrak X_n$, either mode, and let $N(t)$ be the number of Poisson epochs in $(0,t]$.
(a) The path of $Y$ is a measurable function of the initial state $s$, its admission queue included, and of the other
driving data and $U$, written $\xi$.
(b) For every deterministic $t\ge0$ the path of $Y$ up to $t$ is a measurable function of the Poisson epochs in
$[0,t]$, the turn counts and size vectors of the sessions arrived by $t$ (initial sessions, active or queued, and burst
sessions included), $U$ and the tool times. On $\{N(t)=\ell\}$ only $T_1,\dots,T_\ell$ among the fresh turn counts, and
only the tool times of the sessions arrived by $t$, enter.
\end{lemma}

\begin{proof}
We read the proof of Lemma~\ref{A:T1-PathMeas} line by line, quoting each line with $\nu$ for its event index $n$
(here $n$ is the cap). Every line holds in $\mathfrak X_n$, for the reason given; none is replaced.

(a) ``The initial state is event~0'': here the initial state of Definition~\ref{C:G1-Def11}(b), with its active sessions
and its admission queue. Each later event ``is a measurable function of the history before it, of $U$ and of the
driving data'': the kinds are those of Definition~\ref{C:G1-Def11}(d), and the line follows from the next three. ``The
candidate is a measurable function of $\mathcal E_\nu$ and $U$'': rule (G) enters here. The gate's state, the active set
and the admission queue of the event state after the $\nu$-th event, is a measurable function of $\mathcal E_\nu$. The
active sessions are the initially active ones and those gate-admitted among the first $\nu$ events, minus those whose
final turn completes among them; the completion of $(j,k)$ is final when $k=T_j$, and $T_j$ is in the initial state or
is revealed at the arrival of $j$. The queue is the initial queue followed by the sessions of the arrival records in
their order, minus those gate-admitted. So whether (G) holds is measurable, and when it holds the candidate is the gate
admission of the head of the queue, whose record is the time $t_\nu$, that session and its turn~1, with no hit decision
and no evicted items. Otherwise the candidate is the server's, a measurable function of $(\mathcal E_\nu,U)$. Its
replacement by ``no candidate admission'' (Definition~\ref{C:G1-Def11}(e)) tests whether it is the admission of the head
waiting request at a state in which that request fits; the waiting requests in the order of their sends, the running
reservations and the pool are measurable functions of $\mathcal E_\nu$ (the size vectors are revealed at the arrivals),
so the test is measurable. The hit decision and the evictions of an admission are read from the state, after a
miss-replacement rule, if any, which is a measurable function of $(\mathcal E_\nu,U)$. ``The next arrival and the next
end of a tool call'' are measurable functions of the data and of $\mathcal E_\nu$, as in \modelK: the next arrival is
the first epoch or burst not among the arrival records, and the tool calls in progress, with their ends $L+Z$, are read
from $\mathcal E_\nu$ and the tool times; a gate admission starts and ends none. ``The earliest of these, after the fixed
tie rule, is a measurable choice'': the order of Definition~\ref{C:G1-Def11}(e), with the gate candidate first, is
fixed, and the data revealed at the event (a turn count and a size vector at an arrival, $Z_{j,k}$ at a send, nothing at
a gate admission) are coordinates of the data. ``The path is the sequence of these histories, a countable composition of
measurable maps of $(s,\xi)$'': this is the induction over $\nu$ of the paragraph after Definition~\ref{C:G1-Def11}. No
line uses the law of the data, so (a) holds for every process built by this construction from other values of the data
and $U$, such as tool times set to $+\infty$ or the arrivals after a time deleted.

(b) ``Fix $t$ and let $Y^{(t)}$ be built by the same construction from the same data and $U$ with every arrival after
$t$ (fresh or burst) deleted'': the construction of Definition~\ref{C:G1-Def11}(e), with rule (G), the server's
functions, the miss-replacement rule if any and the tie order of $Y$, from the same initial state. It builds $Y^{(t)}$
on every path, because the server's functions are defined on every history; after $t$ the histories of $Y^{(t)}$ may be
ones that $Y$ never has. ``By the induction of Lemma~\ref{A:ST-N}'': the induction of the proof of (N), with the
arrivals after $t$ deleted in place of a tool time moved to $+\infty$. Its step is the next five lines; it shows that
the events of $Y$ and $Y^{(t)}$ at times $\le t$ coincide, with the same revealed data. ``Suppose the first $\nu$
events agree'': with the same revealed data, the $\nu$-th at a time $t_\nu\le t$ (for $\nu=0$, the initial state);
both processes then have the history $\mathcal E_\nu$ of $Y$. ``The candidate is the same function of
$\mathcal E_\nu$ and $U$, and the ends of the tool calls in progress are the same'': the gate's state is the same
function of $\mathcal E_\nu$ in both, as read in (a), so (G) holds in both or in neither. If it holds, both candidates
are the gate admission of the same session at $t_\nu$; if not, both are the server's candidate, the same function of
$(\mathcal E_\nu,U)$ with the same replacement. The tool calls in progress and their ends are read from
$\mathcal E_\nu$ and the common tool times. ``The two processes differ only in the arrivals after $t$'': the next
arrival of $Y^{(t)}$ is that of $Y$ if it is at a time $\le t$, and there is none otherwise, so the objects of $Y^{(t)}$
are a subset of those of $Y$. ``If the $(\nu+1)$-th event of $Y$ is at a time $\le t$'', it is not an arrival after
$t$, and it is the earliest object of $Y$, hence of $Y^{(t)}$: the earliest object is the first by time and, at equal
times, in the fixed strict total order of Definition~\ref{C:G1-Def11}(e), and the first element of a set in a strict
total order is the first element of every subset that contains it (Remark~\ref{C:G1-Rem-tie}). So the $(\nu+1)$-th
events are the same object, with the same record (the session of a gate admission, and the hit decision and evictions
of an admission, are read from the common state or come from the common replacement rule) and the same revealed data.
``If it is at a time $>t$'' (or there is no $(\nu+1)$-th event), every object of either process is at a time $>t$.
(G) fails after the $\nu$-th event, since otherwise its candidate would be an object at $t_\nu\le t$. Neither process
has a further event at a time $\le t$: the induction of the proof of Lemma~\ref{C:G1-Lem12}(b), which uses only the
construction and so applies to $Y^{(t)}$ as well, puts every later event, a later gate admission included, at a time no
earlier than the $(\nu+1)$-th. ``The process $Y^{(t)}$ is built only from'' the epochs in $[0,t]$, the turn counts and
size vectors of the sessions arrived by $t$, $U$ and the tool times of these sessions: its sessions are the initial ones,
active or queued (an initially queued session is queued from time~0, Definition~\ref{C:G1-Def11}(c)), the bursts with
times $\le t$ and the fresh labels arrived by $t$, and the construction reads no datum of another session. ``By the
countable composition of measurable maps of (a)'': (a) holds for $Y^{(t)}$ by its last sentence. So the path of
$Y^{(t)}$ up to $t$, which is the path of $Y$ up to $t$, is a measurable function of these data. ``On
$\{N(t)=\ell\}$'' the fresh sessions arrived by $t$ are those with labels $1,\dots,\ell$: fresh labels are numbered in
the order of their arrival events, as in \modelK, whether or not a session has passed the gate by $t$. So only
$T_1,\dots,T_\ell$ and the tool times of the sessions arrived by $t$ enter.
\end{proof}

The next remark is on the count, Lemma~\ref{C:G1-Lem31}, and its hit certificate, Corollary~\ref{C:G1-Cor32}, in their
notation.
\begin{remark}\label{C:G1-Rem33}
(1) A session $j\in\mathrm{Act}(L)$ that ends at $\epsilon\in(L,S)$ and the session $j'$ admitted right after $\epsilon$
may both be in $J$; $j$ is counted in $\mathrm{Act}(L)$ and in $\mathrm{End}(L,S)$, $j'$ in $\mathrm{Adm}(L,S)$, and
Lemma~\ref{C:G1-Lem31}(iv) charges the pair one slot plus one end. (2) The count does not depend on the convention:
merging a gate admission with the event before it (Remark~\ref{C:G1-Rem14}) moves no admission across $L$ (no gate
admission comes right after a non-final completion, Lemma~\ref{C:G1-Lem12}(d)) or across $S$ (nor right after a send), so
the four sets are the same in $\mathfrak X_n^{=}$. (3) The hit certificate is false for a member with a miss-replacement
rule: the rule ``every follow-up misses'' makes misses with no session ends. The count itself holds for any member.
\end{remark}

The next three statements use the notation of App.~\ref{appC1:t3s}: hypothesis ($\bar X$), $\gamma_k$,
$f_k$, $K_w$, $W'_n(w)$, the window functional $\beta_n$ with $F$ and $m^*$, and $\lambda_S(n,w)$ of
Theorem~\ref{C:T3S}.
\begin{corollary}[The $n$ largest contexts fit]\label{C:T3S-cor}
Under the hypotheses of Theorem~\ref{C:T3S}, if $n\Emax\le\poolM$, the admission queue is empty at arbitrarily large
times almost surely whenever $\lambda<\big((W_h+(n-1)\Delta_{\max})/\mu+D/n\big)^{-1}$.
\end{corollary}

\begin{proof}
Take $\bar x_k=\Emax$, allowed by ($\bar X$), and $w=\Delta_{\max}$. As $\poolM-\bar x_k\ge(n-1)\Emax$, every
$\gamma_k\ge0$, so $f_k\le\Delta_{k+1}\le w$ and $K_w$ is empty: $W'_n(w)=W_h+(n-1)\Delta_{\max}$. As $m^*\ge1$,
$\beta_n\ge1$ and $D/(n\beta_n)\le D/n$. Hence $\lambda<\lambda_S(n,w)$, and Theorem~\ref{C:T3S} applies.
\end{proof}

\begin{remark}\label{C:T3-Rem22}
(a) If $\gamma_k<0$ for all $k$ (the cap certifies no hit), then $K_w=\{1,\dots,K-1\}$ for every $w$,
$W'_n(w)=W_m+w(n-1)\ge W_m$, and $\lambda_S\le\lmiss$, with strict inequality when $P(T\ge2)>0$. (b) With $\bar x_k=\Emax$ the condition $\gamma_k\ge g$ for all $k$
is the condition $(n+g)\Emax\le\poolM$ of Corollary~\ref{C:G1-Cor32}; ($\bar X$) with the true own size is the sharper
condition, proved in Lemma~\ref{C:T3-LemS1}.
\end{remark}

Part~(b) of Lemma~\ref{A:T1-StepL0} also follows from Step~2 of the proof of Theorem~\ref{A:LL-Thm1}, which shows that
the set, read in $X(u)$, is empty.

\begin{lemma}[$\beta_n$ in closed recursive form]\label{C:T3-LemS6}
Let $q=1-e^{-c_{\min}/\bar z}$ and $F_m=F(mc_{\min})$. Then $F_0=0$ and, given $F_0,\dots,F_{m-1}$, the increment
$F_m-F_{m-1}$ is $\mathrm{Binomial}(n-1-F_{m-1},q)$. Hence
\[
\beta_n=\sum_{m=0}^{n-1}P\big(F_j\ge j\ \text{for } j=1,\dots,m\big),
\]
computed exactly by a recursion over the law of $F_m$ on the event $\{F_j\ge j,\ j\le m\}$.
\end{lemma}

\begin{proof}
By memorylessness, given which $R_l$ are $<(m-1)c_{\min}$, the others are $(m-1)c_{\min}$ plus i.i.d.\
$\mathrm{Exp}(\bar z)$, so each lands in $[(m-1)c_{\min},mc_{\min})$ independently with probability $q$. $m^*>m$ if and
only if $F_j\ge j$ for $j=1,\dots,m$, and $E[m^*]=\sum_{m\ge0}P(m^*>m)$ with $P(m^*>m)=0$ for $m\ge n$.
\end{proof}

In the calibrated model (Sec.~\ref{appC1:proxy}) the recursion gives $\beta_2=1.05517$, $\beta_4=1.18361$, $\beta_7=1.43603$,
$\beta_9=1.65969$ and $\beta_{12}=2.11730$ with the full-precision calibration inputs ($\lref=0.071534021$ and
$\mu_{\max}=0.233332255$ sessions/s); with the rounded inputs of
Sec.~\ref{appC1:proxy}, $c_{\min}$ differs by $3\times10^{-7}$ and $\beta_9$, $\beta_{12}$ are $1.65970$, $2.11731$. No
certified ratio changes.

\begin{table}[ht]
\caption{Theorem~\ref{C:T3S} in the calibrated model: at each pool, the cap with the largest certified rate \clause{T3SABEST}.
Terms in seconds; $\beta_n$ is a
count. Unit-rate server; rates rounded down.}\label{appC1:tab}
\centering\footnotesize\setlength{\tabcolsep}{2.5pt}
\begin{tabular}{@{}rrrrrrrl@{}}
\toprule
pool $\poolM$ & $n$ & $\gamma_k$ & $w$ & $\lvert K_w\rvert$ & $\beta_n$ & $W'_n(w)$ & $\lambda_S/\lref$\\
\midrule
150{,}000 & 4 & $-1$ to 0 & 1.7053 & 22 & 1.18361 & 11.1797 & \num{T3SA150}\\
300{,}000 & 7 & 0 to 1 & 0.5484 & 36 & 1.43603 & 11.7926 & \num{T3SA300}\\
600{,}000 & 9 & 5 to 6 & 0.3181 & 10 & 1.65969 & 7.4104 & \num{T3SA600}\\
955{,}757 & 12 & 11 to 12 & 0.2218 & 0 & 2.11730 & 6.7256 & \num{T3SA956}\\
\bottomrule
\end{tabular}
\end{table}

\subsection{The cap as a closed network fed by a queue}\label{CN:sec}

Theorem~\ref{C:T3S} bounds the work of the gated model from above and its cap-idle time from below, path by path. This
sub-section uses instead that, while the admission queue is not empty, the $n$ active sessions form a closed system whose
sessions are replaced as they end. Under unit-rate processor sharing, exponential tool times and sizes and costs set by
the turn index, the stability region of the gated model is bracketed by the long-run completion rates of that closed
system, in either mode and at every pool (Theorem~\ref{appS:thm-sat}). In free mode with $n\Emax\le\poolM$ every
follow-up whose previous turn is not in the initial state hits, for any server (Lemma~\ref{appN:lem-free}); this gives a
proved rate for every server of Theorem~\ref{thm:cap} (Corollary~\ref{CN:cor-free}), and under processor sharing a single
threshold (Proposition~\ref{CN:prop-exact}), which, on the product form of the closed network proved in App.~\ref{PF:sec}
(exponential tool times; stationarity only), is the standard closed-network Erlang/Jackson throughput formula (Remark~\ref{CN:rem-cpf}). Every number below is a number of the calibrated model
(App.~\ref{appC1:proxy}), not an engine measurement.

\paragraph{Setting (CN).} The gated model $\mathfrak X_n$ (Definition~\ref{C:G1-Def11}), keep or free mode, any pool
$\poolM\ge\Emax$, with: the server (PS) of App.~\ref{D:LT-sec4} (unit-rate processor sharing over the running requests;
the head is admitted at the first instant at which $\sum_{\rm running}e+e_{\rm head}\le\poolM$; it obeys (W), so $\mu=1$,
and (I)) together with the gate rule (G); sizes and costs that depend on the turn index only, the first half of (D) of
App.~\ref{D:LT-sec4} ($e_{j,k}=e_k$, $x_{j,k}=x_k$, $c^m_{j,k}=c^m_k$, $c^h_{j,k}=c^h_k$), with (H1), (H2); Poisson($\lambda$)
fresh arrivals, i.i.d.\ turn counts $T\le K$ with $G_2=P(T\ge2)>0$, exponential tool times $Z\sim\mathrm{Exp}(\bar z)$
for all sessions (initial residuals included), (P5); a finite initial state with $N_0$ initial sessions; $B<\infty$
bursts, the last at $t_B$; the model's hit rule. $W_h$, $W_m$, $D$, $c_{\min}$, $\Wmax$ are as in App.~\ref{appC1:t3s};
$c^m_{\max}=\max_kc^m_k$. Initial and burst sessions are \emph{given-count} sessions (their turn counts are given,
Definition~\ref{C:G1-Def11}(a)); fresh sessions are \emph{random-count} sessions.

App.~\ref{appN:gated} and~\ref{appS:sat} state and prove, under (CN), the lemmas and the bracket that this
sub-section builds on: turn counts revealed at the gate, with the filtration $(\mathcal F'_t)$
(Lemma~\ref{appS:lem-rep}); the saturated system $\Sigma_n$ with its facts \ref{appS:T1} to~\ref{appS:T4}, its
discrete states and its long-run completion rates $X_c$, with $X_-(n,\poolM)$ their minimum and $X_+(n,\poolM)$ their
maximum (Lemma~\ref{appS:lem-sat}); the bracket of the stability region (Theorem~\ref{appS:thm-sat}); and no miss in free mode
when $n$ full contexts fit (Lemma~\ref{appN:lem-free}). Their notation is used below. As in the paper, \emph{positive
recurrent} means the return to empty of Theorem~\ref{appS:thm-sat}(i): from every stopping time $t\ge t_*$ the time to
the next instant at which no session is present has conditional mean at most $C(1+Q(t))$.

Lemma~\ref{appN:lem-free} is false in keep mode for every $n\ge2$, at any slack: an ended session's item is more recent
than the item of a session in a long tool call, so LRU evicts the latter first. (For $n=1$ it holds in keep mode too:
while the only active session is in a tool call, the gate admits no one, no request is admitted and nothing is evicted.) In the calibrated sizes with $n=2$ and
$\poolM=2\Emax=80{,}900$ tokens: session $i$ is in a tool call after turn 59 (item 39{,}800), session $j$ completes its
final turn 60 (item 40{,}450, kept), and the next session is admitted with $e_1=2{,}100$; then $39{,}800+40{,}450+2{,}100>\poolM$,
$i$'s item is evicted, and turn 60 of $i$ misses. With exponential tool times such paths have positive probability. In
keep mode with $(n+g)\Emax\le\poolM$ a miss needs more than $g$ session ends during the tool call
(Corollary~\ref{C:G1-Cor32}), and for every $g$ and every $n\ge2$ such a miss has positive probability: during one
exponential tool call of $i$ another slot can end arbitrarily many sessions (Poisson arrivals supply them), each kept item
of these has size at least $x_{\min}>0$ and is more recent than $i$'s, and LRU evicts older idle items first, so once
these items no longer fit beside the next admitted request, $i$'s item is evicted.

\begin{corollary}[A proved free-mode rate for every server]\label{CN:cor-free}
Under the hypotheses of Theorem~\ref{C:T3S} (any server of (W$_\mu$), normalized; ($\bar X$) not needed), in free mode
with $n\Emax\le\poolM$, the gated model is stable in the weak sense at every
\[
\lambda\ <\ \lambda_F(n,\mu):=\Big(\frac{W_h}{\mu}+\frac{D}{n\beta_n}\Big)^{-1}.
\]
Under (CN) (so $\mu=1$ and the server is (PS)) it is positive recurrent in the sense of Theorem~\ref{appS:thm-sat}(i) there.
\end{corollary}
\begin{proof}
Every follow-up of a fresh session has its previous turn completing at an event, so it hits (Lemma~\ref{appN:lem-free}(a)):
$\mathrm{Miss}(t)=\emptyset$ in Step~1 of the proof of Theorem~\ref{C:T3S}, and the first inequality
of~\eqref{appC1:workbound} gives service in $[0,t]$ at most
$V^m(0)+B\Wmax+\sum_{j\le N(t)}(c^m_1+\sum_{2\le k\le T_j}c^h_k)$; so $\limsup_t\mathrm{Busy}(t)/t\le\lambda W_h/\mu$
almost surely. Steps~2 and~3 of that proof and Lemma~\ref{C:T3-LemS4} are unchanged and give $1\le\lambda(W_h/\mu+D/(n\beta_n))$
on $\Omega_Q$. Under (CN), Lemma~\ref{appS:lem-sat}(d) gives $X_-\ge\lambda_F(n,1)$; apply Theorem~\ref{appS:thm-sat}(i).
\end{proof}

With $n\Emax\le\poolM$, $\gamma_k\ge0$ for every $k$, and Theorem~\ref{C:T3S} with $w=\max_kf_k$ gives
$W'_n(w)=W_h+(n-1)\max_kf_k$; Corollary~\ref{CN:cor-free} removes the term $(n-1)\max_kf_k$, which free mode makes
unnecessary. It rests on no product form.

\begin{corollary}[Theorem~\ref{thm:cap}'s rates in the strong sense under processor sharing]\label{CN:cor-T2}
Under (CN) with $(\bar X)$, the gated model is positive recurrent in the sense of Theorem~\ref{appS:thm-sat}(i) at every
$\lambda<\max_w\lambda_S(n,w)$, in keep or free mode. In the calibrated model, Theorem~\ref{C:T3S} certifies
\num{T3SA956}\,\lref{} at 955{,}757 tokens with $n=\num{T3SAN956}$ (\clause{T3SA}) and \num{T3SA600}\,\lref{} at 600{,}000
tokens with $n=\num{T3SAN600}$ (the certificate \clause{T3SA600}); under the server (PS) these rates hold in the
positive-recurrence sense.
\end{corollary}
\begin{proof}
Lemma~\ref{appS:lem-sat}(d) gives $X_-\ge\max_w\lambda_S(n,w)$; apply Theorem~\ref{appS:thm-sat}(i). The calibrated model has
deterministic sizes, costs by turn index, exponential tool times and turn counts $T\le K$ with $P(T\ge2)>0$, so it
satisfies (CN) and ($\bar X$) with $\bar x_k=e_k$.
\end{proof}

Corollary~\ref{CN:cor-T2} upgrades the sense of stability, not the rates, and only for processor sharing:
Theorem~\ref{C:T3S} holds for every server of (W$_\mu$), while Theorem~\ref{appS:thm-sat} needs a server whose next event is a
fixed function of the current state and reads no turn count, which the proofs use through Lemma~\ref{appS:lem-rep} and the
Markov property.

\begin{proposition}[One threshold in free mode when $n$ full contexts fit]\label{CN:prop-exact}
Under (CN), free mode and $n\Emax\le\poolM$: $X_-(n,\poolM)=X_+(n,\poolM)$. So the gated model is positive recurrent in
the sense of Theorem~\ref{appS:thm-sat}(i) below this common value, its queue grows linearly above it, and at every
$\lambda$ no follow-up of a fresh session misses (Lemma~\ref{appN:lem-free}).
\end{proposition}
\begin{proof}
Call a cap-idle instant \emph{regular} if no active session is in a tool call that was in progress at time 0; after
the end of the last such tool call (at most $n$, finite almost surely) every cap-idle instant is regular. From a regular
cap-idle instant on, every follow-up hits and every request is admitted at its send (Lemma~\ref{appN:lem-free}, \ref{appS:T1}). So the
\emph{projected} path after a regular cap-idle stopping time $\tau$ (turn indices, turn counts, residual works and residual
tool times of the slots, and the completions) is a measurable function of the projection $\bar{\mathbf d}(\tau)$ of
$\mathbf d(\tau)$ on the turn indices and turn counts and of the independent data of Lemma~\ref{appS:lem-sat}(b); the pool is
never read. Hence the projected discrete states at the regular entrances form a Markov chain on the finite set of
projected states, with a kernel $\bar P$ that does not depend on the pool, and the completions between entrances are
functions of the projected path. \emph{One class for $\bar P$.} Pick $t^*\ge2$ with $P(T=t^*)>0$ ($G_2>0$). From any
projected state, with positive probability the slots, one at a time and while the others stay in long tool calls, run
their sessions to the end with short tool calls, each next session has $T=t^*$, and the slot then stays in the tool call
after its turn~1; when the last slot completes its turn~1, the entrance has the projected state $\bar s^*$ in which every
slot is in the tool call after turn~1 of a session with $T=t^*$. So $\bar s^*$ is reachable from every projected state,
and $\bar P$ has exactly one closed class. \emph{One limit.} The renewal-reward argument of
Lemma~\ref{appS:lem-sat}(c), run on the visits of the projected chain to $\bar s^*$, gives one constant $X^{\rm free}$ with
$E_\Sigma(t)/t\to X^{\rm free}$ almost surely from every $y$. For every closed class $\mathcal C_c$ of the full chain,
$X_c$ is the almost sure limit of $E_\Sigma(t)/t$ on the event that the full chain enters $\mathcal C_c$, so
$X_c=X^{\rm free}$. (The full chain may have several closed classes: an idle item of the initial state whose owner is not
active is evicted only on demand, and in free mode with $n\Emax\le\poolM$ demand need never reach it; but every class has
the same projection.) The consequences are Theorem~\ref{appS:thm-sat} and Lemma~\ref{appN:lem-free}.
\end{proof}

\begin{remark}[The value of the threshold; closed-network product form (App.~\ref{PF:sec}); exponential tool
times; stationarity only]\label{CN:rem-cpf}
Under (CN) in free mode with $n\Emax\le\poolM$, by Lemma~\ref{appN:lem-free} $\Sigma_n$, after the follow-ups of the
sessions in tool calls at time 0, never misses and never delays an admission. Since the turn counts are drawn at
admission \ref{appS:T2} and the dynamics read $T_j$ only through $\mathbf 1\{T_j\ge k\}$ at the completion of turn $k$ (the proof of
Lemma~\ref{D:LT-Lem40}, which uses only this), $\Sigma_n$ is then, in law, the following closed network of $n$ customers
(the slots): one unit-rate processor-sharing station with classes $P_1,\dots,P_K$ and deterministic works $c_1=c^m_1$,
$c_k=c^h_k$ ($k\ge2$); one infinite-server station with tool classes $T_1,\dots,T_{K-1}$ and $\mathrm{Exp}(\bar z)$
services; routing $P_k\to T_k$ with probability $G_{k+1}/G_k$, $P_k\to P_1$ otherwise (the session ends and the next is
admitted at once), $T_k\to P_{k+1}$. The statement, proved in Corollary~\ref{PF:cor-A3} from Theorem~\ref{PF:thm-A}(b):
the law $\pi_n$ under which the number $J$ at the processor-sharing station has
\[
\pi_n(J=j)=\frac{W_h^{\,j}D^{\,n-j}/(n-j)!}{\sum_{i=0}^nW_h^{\,i}D^{\,n-i}/(n-i)!},\qquad 0\le j\le n,
\]
and, given $J=j$, the $j$ server customers carry i.i.d.\ (class, residual) pairs, class $k$ with probability $G_kc_k/W_h$
and residual $\mathrm{Uniform}(0,c_k)$, and the $n-j$ tool customers carry i.i.d.\ tool classes, $k$ with probability
$G_{k+1}/E[T-1]$, is stationary for this network with the residual works in its state. The traffic equations are solved
by $\rho_{P_k}=G_k$, $\rho_{T_k}=G_{k+1}$ (check: $\sum_k\rho_{P_k}(1-G_{k+1}/G_k)=\sum_k(G_k-G_{k+1})=1=\rho_{P_1}$), and
the sums over classes give $\sum_kG_kc_k=W_h$ and $\bar z\sum_kG_{k+1}=D$. Its classical forms: for exponential works
the product form of closed multi-class networks of processor-sharing and infinite-server stations with class switching
\citep{baskett1975open}; for the deterministic works here \citet[Theorem~2 and Example~1, $\nu=0$]{zachary2007note}. The
statement itself is Corollary~\ref{PF:cor-A3}, proved in Section~\ref{PF:sec} for tool times $\mathrm{Exp}(\bar z)$, for
stationarity only (no uniqueness, no convergence in law); that proof does not use the classical forms, whose hypotheses
are not checked here.

\emph{The value, given the stationarity of $\pi_n$.} The common value of Proposition~\ref{CN:prop-exact} is then
\begin{gather*}
X(n):=\frac{1-p_0(n)}{W_h},\\
p_0(n)=\pi_n(J=0)=\Big(\sum_{j=0}^{n}\frac{n!}{(n-j)!}\Big(\frac{W_h}{D}\Big)^{j}\Big)^{-1}.
\end{gather*}
Let $a$ be the almost sure limit of the cap-idle fraction of $\Sigma_n$; it exists and is the same from every $y$, by the
proof of Proposition~\ref{CN:prop-exact} with the cap-idle time as the reward. Start $\Sigma_n$ from $\pi_n$, with each
active session's turn count drawn from the law of $T$ given $T\ge k$ at its turn index $k$, and with a pool that holds
exactly the items of the sessions in tool calls (they fit: $n\Emax\le\poolM$); the start is random and is handled as in
the paragraph ``Starts drawn from $\pi$'' of App.~\ref{D:LT-sec4} (condition on it and integrate). From this start the
follow-ups of the sessions in tool calls at time 0 also hit: in the argument of Lemma~\ref{appN:lem-free}(a), every idle
item more recent than $i$'s was inserted after time 0 or is the item of a session in a tool call at time 0 that has not
yet been admitted again, and in both cases its owner is active. So the projected process is the network above started
from $\pi_n$, which is stationary by Theorem~\ref{PF:thm-A}(b); the expected cap-idle fraction on $[0,t]$ is
$\pi_n(J=0)$ for
every $t$ (in $\Sigma_n$ cap-idle is $J=0$), and bounded convergence gives $a=p_0(n)$. In $\Sigma_n$ the server works at
rate 1 exactly when some request is outstanding, so $\mathrm{Busy}(t)/t\to1-p_0(n)$. With no miss, the work served by $t$
is $\sum_{j\le A(t)}(c^m_1+\sum_{2\le k\le T'_j}c^h_k)$ up to at most $2n\Wmax$ (the sessions active at time 0 and those
in progress at $t$), and by the strong law $A(t)W_h/t\to1-p_0(n)$; $A(t)=E_\Sigma(t)$. Each term $n!/(n-j)!$ of the sum
increases with $n$ and a term is added, so $p_0(n)$ decreases and $X(n)$ increases with $n$; and
$\lambda_F(n,1)\le X(n)\le\min(n/(D+W_h),1/W_h)$ by Lemma~\ref{appS:lem-sat}(d). So, by the stationarity of $\pi_n$, among
the caps
$n\le n_\poolM=\lfloor\poolM/\Emax\rfloor$ in free mode the threshold is $X(n)$, the largest is $X(n_\poolM)$, and no such
cap is stable above its $X(n)$ (Theorem~\ref{appS:thm-sat}(ii)). Column $X$ of Table~\ref{CN:tab} and every value of
$X(n)$ quoted in Sec.~\ref{CN:numbers} (for instance $X(12)=2.1393\,\lref$) rest on this remark; no proved statement
of this sub-section does.
\end{remark}

\begin{remark}[What is standard]\label{CN:rem-std}
Every ingredient is classical. Theorem~\ref{appS:thm-sat} is an instance of the \emph{saturation rule}: a queue that feeds a
system whose throughput under an inexhaustible supply is $X$ is stable below $X$ and unstable above it
\citep{baccelli1995saturation}; the proof here is the elementary one for a process whose inner part, seen at its cap-idle
instants, is a finite Markov chain, with a Foster-type drift for the queue, and it gives a two-sided bracket
$[X_-,X_+]$ rather than one threshold. $X(n)$ is the throughput of the finite-source (machine-interference) system with $n$
sources, think time $D$ and processor-sharing demand $W_h$, from the product form of closed networks
\citep{baskett1975open} and its insensitivity \citep{zachary2007note}; $n/(D+W_h)$ is its asymptotic bound
\citep{denning1978operational}. What is specific to the cache is Lemma~\ref{appN:lem-free} (free mode removes every miss once
$n$ full contexts fit, for any server; keep mode does not), the counterexample after it, Corollary~\ref{CN:cor-free}, and
the use of these facts to give the gated cache model a threshold set by its saturated system.
\end{remark}

\begin{corollary}[A rule for the cap at a new pool]\label{CN:cor-rule}
In the setting (CN), for a pool $\poolM$ with $n_\poolM=\lfloor\poolM/\Emax\rfloor$:
\begin{enumerate}[(a),leftmargin=*,itemsep=1pt]
\item (Free mode; proved.) Every cap $n\le n_\poolM$ is positive recurrent at every $\lambda<\lambda_F(n,1)$ and at every
$\lambda<X_-(n,\poolM)=X_+(n,\poolM)$, its queue grows linearly above this common value, and it never misses a
follow-up of a fresh session; among these caps $n_\poolM$ gives the largest rate $\lambda_F$. (The value of the common
threshold, $X(n)$, rests on the product form of Remark~\ref{CN:rem-cpf}, proved in App.~\ref{PF:sec} for exponential tool
times; stationarity only.)
\item (Keep mode; proved.) Every cap $n$ is positive recurrent at every $\lambda<\max_w\lambda_S(n,w)$ (Corollary~\ref{CN:cor-T2}).
\item (Any cap, either mode.) Stability is decided below $X_-(n,\poolM)$ and above $X_+(n,\poolM)$, the long-run
completion rates of a closed population of $n$ sessions that are replaced as they end (Theorem~\ref{appS:thm-sat}). They can be
estimated by simulating that closed population, with no arrival process; a simulation is an estimate, not a proof, and it
does not separate $X_-$ from $X_+$.
\end{enumerate}
\end{corollary}
\begin{proof}
(a) Corollary~\ref{CN:cor-free} and Proposition~\ref{CN:prop-exact}. $\beta_n$ does not decrease with $n$: build
$m^*$ of~\eqref{appC1:beta} for $n$ and $n+1$ from $R_1,\dots,R_{n-1}$ and $R_1,\dots,R_n$; $F$ only grows, so the
first $m$ with $F(mc_{\min})\le m-1$ does not come earlier. Hence $n\beta_n$ increases with $n$, and so does
$\lambda_F(n,1)$. (b) Corollary~\ref{CN:cor-T2}. (c) Theorem~\ref{appS:thm-sat}.
\end{proof}

The rule in (a) is a rule among the caps whose full contexts fit: at 150{,}000 tokens Theorem~\ref{C:T3S} at caps that
certify no hit gives $0.9992\,\lref$ at $n=80$, the largest cap searched, more than $\lambda_F(3,1)=0.5628\,\lref$ and
$X(3)=0.5696\,\lref$ (Remark~\ref{CN:rem-cpf}); all three are below \lref{} (Remark~\ref{C:T3-Rem22}(a)). The engine tests
chose their caps by the engine's form of (c): the smallest population whose closed-population throughput, measured on the
engine, reached 0.95 of its peak. Theorem~\ref{appS:thm-sat} says that in the model this quantity, and not a pathwise
certificate, brackets the stability threshold; it does not say that an engine is the model.

\subsection{The engine caps in the calibrated model}\label{CN:numbers}

\paragraph{The constants of Theorem~\ref{appS:thm-sat}.} In the calibrated model $c^m_{\max}=2.9454$\,s, $G_2=14/15$ and
$\bar z=5$\,s, so $\ell=2nc^m_{\max}$ and $q=G_2^{\,n}e^{-3n\ell/\bar z}$ of Lemma~\ref{appS:lem-sat}(a) give
$\log_{10}(1/q)=75.4$, 221.4, 301.3, 614.6, 812.7, 3538.1 and 6289.4 at $n=7$, 12, 14, 20, 23, 48 and 64. So $\ell/q$
exceeds $10^{77}$\,s at every one of these caps, and $C\ge\Delta\ge\ell/q$ in the proof (the choice of $\Delta$ with
$\varepsilon=(X_--\lambda)/3$ forces $\Delta\ge\ell/q$): the
positive recurrence of Theorem~\ref{appS:thm-sat}(i) and Corollary~\ref{CN:cor-T2} says that the mean time to empty is
finite and carries no time scale.

\paragraph{Certified rates.} Table~\ref{CN:tab} gives, at each pool, the largest cap whose full contexts fit, the proved
free-mode rate $\lambda_F$ there (Corollary~\ref{CN:cor-free}, any server of (W) in free mode, weak sense; positive
recurrence under (PS); the values are for $\mu=1$), $X$ there (Remark~\ref{CN:rem-cpf}, free mode, product form proved
in App.~\ref{PF:sec}, stationarity only), and
Theorem~\ref{C:T3S}'s best rate among the caps that certify a hit, in the positive-recurrence sense under processor sharing
(Corollary~\ref{CN:cor-T2}, either mode). In free mode Corollary~\ref{CN:cor-free} certifies a rate above \lref{} at
300{,}000 tokens, where Theorem~\ref{C:T3S} certifies none; the engines run in keep mode, so this concerns a retention mode
that the engine tests did not use.

\begin{table}[ht]
\caption{Certified rates in the calibrated model (unit-rate server, exponential tool times), in units of \lref, rounded
down (the last column up). $n_\poolM=\lfloor\poolM/\Emax\rfloor$. Free mode: $\lambda_F$ (Corollary~\ref{CN:cor-free}, proved, any server of
(W$_\mu$) with $\mu=1$) and $X$ (Remark~\ref{CN:rem-cpf}, product form proved in App.~\ref{PF:sec}, stationarity only;
processor sharing). Either mode:
Theorem~\ref{C:T3S} \clause{T3SABEST}, in the positive-recurrence sense under processor sharing
(Corollary~\ref{CN:cor-T2}); at 600{,}000 tokens the certificate \clause{T3SA600}, and at 955{,}757 tokens Theorem~\ref{C:T3S}
holds \clause{T3SA}. Last column: $1/(W_h\lref)$, rounded up, since no cap is stable above $1/W_h$, for any server
with $\sigma\le1$. Model numbers, not engine measurements.}\label{CN:tab}
\centering\footnotesize\setlength{\tabcolsep}{2pt}
\begin{tabular}{@{}rrrrrr@{}}
\toprule
pool $\poolM$ & $n_\poolM$ & $\lambda_F(n_\poolM)$ & $X(n_\poolM)$ & Thm.~\ref{C:T3S}, & $1/(W_h\lref)$\\
 & & free & free & best cap that & \\
 & & & & certifies a hit ($n$) & \\
\midrule
150{,}000 & 3 & 0.5628 & 0.5696 & \num{T3SA150} (4) & \num{CNWHINV}\\
300{,}000 & 7 & 1.2559 & 1.3028 & \num{T3SA300} (7) & \num{CNWHINV}\\
600{,}000 & 14 & 2.2462 & 2.4305 & \num{T3SA600} (\num{T3SAN600}) & \num{CNWHINV}\\
955{,}757 & 23 & 2.9482 & 3.1870 & \num{T3SA956} (\num{T3SAN956}) & \num{CNWHINV}\\
\bottomrule
\end{tabular}
\end{table}

\paragraph{The engine caps.} The engine tests used the caps 20 at 300{,}000 tokens (1.35 and 1.65\,\lref), 48 at
600{,}000 tokens on the H200 (1.5 and 2.0), 64 at the engine's native pool (2.5 and 4.0) and 12 in the trace-fitted cell; the native-pool cap test (App.~\ref{app:policies}) used 12 at 955{,}757 tokens at 1.40,
below the rate certified for that cap: capped, the engine kept its hits in \num{CAPTGOOD} seed values; uncapped, it fell
into the trap in \num{CAPTTRAP}, leaving little uncapped collapse to contrast against.
\emph{None of the four caps of
the engine tests (20, 48, 64, and 12 in the trace-fitted cell) is certified above \lref{} by any result of this
sub-section, of App.~\ref{app:capproofs}.} The calibrated model is fitted to the 300{,}000-token A100 cell; it is not a model of the H200
cell, of the trace-fitted workload or of the own-pool cell at high rates, and it says nothing about the trace-fitted cell's
cap.
\begin{itemize}[leftmargin=*,itemsep=1pt]
\item \emph{12 at 955{,}757 tokens (the cap test)} is the only cap of the engine tests whose full contexts fit
(485{,}400 tokens). In keep mode, the engines' mode, it is positive recurrent under (PS) up to \num{T3SA956}\,\lref{}
(Corollary~\ref{CN:cor-T2}; Theorem~\ref{C:T3S}'s certificate, \clause{T3SA}). In free mode it is stable up to
$\lambda_F(12,1)=1.9988\,\lref$ for any server of (W$_\mu$) with $\mu=1$ (Corollary~\ref{CN:cor-free}), and under (PS) its
threshold is $X(12)=2.1393\,\lref$ on the product form proved in App.~\ref{PF:sec} (Remark~\ref{CN:rem-cpf}; stationarity
only). The cap test's
rate, 1.40, lies below all three; only the first concerns the engines' mode.
\item \emph{20 at 300{,}000, 48 at 600{,}000 and 64 at 955{,}757 tokens} do not fit (809{,}000, 1{,}941{,}600 and
2{,}588{,}800 tokens). Proved: positive recurrence under (PS) below $\lambda_S$, 0.9502, 0.9974 and 0.9987\,\lref{}
(rounded down); queue growth above $\min(n/(D+W_h),1/W_h)=1/W_h$, that is above $\num{CNWHINV}\,\lref$. Nothing above \lref{} is certified, so none of their tested rates is.
\item \emph{4.0 at the native pool} exceeds $1/(W_h\lref)=\num{CNWHINV}$, the all-hit capacity of the calibrated model. There no cap
is stable, even in the weak sense, for any server with $\sigma\le1$ and any tool-time law: the fresh sessions admitted by
$t$ are the labels $1,\dots,A(t)$, all but at most $n$ of them have ended, each ended one received at least
$c^m_1+\sum_{2\le k\le T_j}c^h_k$ of service, and the service in $[0,t]$ is at most $t$; so the strong law gives
$\limsup_tA(t)/t\le1/W_h$ and $\liminf_tQ(t)/t\ge\lambda-1/W_h>0$ almost surely, as in the proof of
Proposition~\ref{appN:prop-ceiling}. The engine's no-burst arm kept its hits at 4.0 at its native pool, so the calibrated model, whose
$W_h$ comes from the 300{,}000-token cell, does not describe that cell at that rate.
\end{itemize}

\paragraph{The calibrated model at its native pool (simulation).} The calibration sets $1/W_h=\mu_{\max}$, the closed-loop
maximum measured in the calibration at 300{,}000 tokens, so $1/(W_h\lref)=\num{CNWHINV}$. In the model at 300{,}000 tokens the
saturated throughput, simulated at every cap from 16 to 24 (8 seeds of 80{,}000\,s), is largest at $n=20$: $2.959\pm0.013$
in keep mode and $3.015\pm0.013$ in free mode (3.015 also at $n=21$), with 1.3\% and 0.4\% of follow-ups missed; it falls
on both sides. So no cap simulated at 300{,}000 tokens (16 to 24, and the grid 28, 32, 40, 48, 56, 64, 80, 96 below)
reaches the closed-loop rate that the calibration measured there; for $n\le17$ the proved ceiling $n/(D+W_h)$
(Lemma~\ref{appS:lem-sat}(d); 3.2514\,\lref{} at $n=17$) already excludes it, and caps 25 to 27 and the caps between the
grid points were not simulated. The model is strained at 300{,}000 tokens, and at the native pool, where the engine kept its hits at 4.0, it
is contradicted. Model numbers at the engine caps are weak evidence about the engines.

\paragraph{Simulations (not results of a theorem).} A simulator of $\Sigma_n$ in the calibrated model (unit-rate processor
sharing, keep and free mode; 8 seeds of 80{,}000\,s on a grid of caps, and 16 seeds of 300{,}000\,s at the engine caps,
the first tenth discarded) gives, in free mode at $n=12$ and 955{,}757 tokens, $2.1399\pm0.0029\,\lref$ (mean $\pm$ s.e.)
against $X(12)=2.1393$; at every cap whose full contexts fit, no follow-up missed, in either mode. Past the fit the
saturated throughput first follows $X(n)$ and then falls to about \lref, because the closed system itself loses its hits
when its contexts do not fit (keep mode: at 300{,}000 tokens 2.96 at $n=20$, 2.55 at 23, 1.21 at 28 and 1.0 from 32; at
600{,}000 tokens 3.26 at 40, 1.02 at 56; at 955{,}757 tokens 3.25 at 64 and 1.14 at 80). At the engine caps, in keep mode:
$2.958\pm0.005\,\lref$ at 20 and 300{,}000 tokens (1.3\% of follow-ups missed) and $3.263\pm0.004$ at 64 and 955{,}757
tokens ($2\times10^{-5}$ missed). At 48 and 600{,}000 tokens the saturated throughput is not resolved: the system is
bistable between the two regimes (3.26 at $n=40$, 1.02 at 56), single runs of 300{,}000\,s range from 1.77 to 2.21\,\lref{}
with 28\% of follow-ups missed on average, and their mean is an average over metastable phases, not an estimate of a
threshold. In the open gated model with a burst of 200 sessions at 1{,}000\,s (keep mode), every run at the engine caps and
rates (20 at 1.35 and 1.65; 48 at 1.5 and 2.0; 64 at 2.5; 12 at 1.40) ended with an empty gate queue or one that was falling;
at 48, 600{,}000 tokens and 2.0, two of 8 runs of 300{,}000\,s had gate-queue excursions to 1{,}160 and 2{,}171 sessions
before draining. So in the calibrated model the caps 20 and 64 ran well below their simulated saturated throughputs, 12 at
1.40 below its certified rate, and for 48 at 2.0 the model gives no resolved comparison. The calibrated model is fitted to
the 300{,}000-token A100 cell; it is not a model of the H200 cell, of the trace-fitted cell or of the own-pool cell at high
rates.

%% file: sections/lean/appCapN.tex
\providecommand{\supp}[1]{S.??}
\ifcsname conjecture\endcsname\else\theoremstyle{plain}\newtheorem{conjecture}[theorem]{Conjecture}\fi
\ifcsname example\endcsname\else\theoremstyle{definition}\newtheorem{example}[theorem]{Example}\fi
\theoremstyle{plain}

\section{Lossless remedies in the model}\label{app:lossless}

This appendix proves the statements of Sec.~\ref{sec:cap}. A remedy is \emph{lossless} if it refuses no session; in
the model it may delay the send of any turn, the first (a gate) or a later one (parking at a turn boundary), while
admission inside the engine stays first come, first served and eviction stays LRU. We prove that a follow-up can hit
only if the cache items of the requests outstanding in the engine leave room for its own (Lemma~\ref{appN:lem-cert});
that a remedy under which this fails at every send is trapped, and unstable above \lmiss{}
(Theorem~\ref{appN:thm-trap}); that a lossless remedy that keeps up above \lmiss{} must save at hits a share of the
work that hits can save, fixed by the arrival rate, \lmiss{} and the all-hit work (Theorem~\ref{appN:thm-work}, Corollary~\ref{appN:cor-forms}); and that
no count cap computed from the pool, \lmiss, the costs, the turn law and the sizes is stable for every workload
(Proposition~\ref{appN:prop-blind}). App.~\ref{appS:sec}, which comes before these results, gives a cap that reads
the mean tool time: a rule computes
it from the pool, the size schedule, the turn law, the mean tool time and the per-turn costs, and a sharper certificate
proves its rates (Theorems~\ref{appS:thm-any} and~\ref{appS:thm-ps}). App.~\ref{GB:sec} carries parts (i) and (ii) of
the latter, on the event that infinitely many follow-ups are sent, to every count-bounded record gate
(Definition~\ref{GB:def}), shedding at $n$ included, which refuses. App.~\ref{FT:sec} extends the model to $R\ge2$
parallel replicas behind a router or pooled gate. Every
statement is about the model; none is about an engine.

\subsection{Setting and notation}\label{appN:setting}

We use \modelK{} (Definition~\ref{A:modelK}) and the gated class $\mathfrak X_n$ (Definition~\ref{C:G1-Def11}), with
their notation. A session $j$ has $T_j\le K$ turns. Request $(j,k)$ has reservation $e_{j,k}$ and item $x_{j,k}$. It is
sent at $S_{j,k}$, admitted at $A_{j,k}$ and completed at $L_{j,k}$; $Z_{j,k}$ is the tool time after turn $k$. Turn
$k$ has work $c^h_k$ on a hit and $c^m_k$ on a miss, with $0<c^h_k\le c^m_k$ and $c^h_1=c^m_1$ (rule (C)). Put
$\Delta_k=c^m_k-c^h_k$ for $k\ge2$, $G_k=P(T\ge k)$, and
\begin{gather*}
W_m=\sum_kG_kc^m_k=1/\lmiss,\qquad W_h=c^m_1+\sum_{k\ge2}G_kc^h_k,\\
W_m-W_h=\sum_{k\ge2}G_k\Delta_k,\qquad \Wmax=\sum_{k\le K}c^m_k,\\
\Delta_{\max}=\max_{k\ge2}\Delta_k,\qquad D=E[T-1]\,\bar z .
\end{gather*}
In the calibrated model $\lmiss=\lref$ (Sec.~\ref{sec:model}). Rates are normalized so that the server's total rate
obeys $\sigma\le1$ (Lemma~\ref{A:UI-Lem0p}; the upper half of (W$_\mu$)). For a fresh session $j$ put
\begin{gather*}
W^m_j=\sum_{k\le T_j}c^m_k,\qquad W^h_j=c^m_1+\sum_{2\le k\le T_j}c^h_k,\\
P_j=W^m_j-W^h_j=\sum_{2\le k\le T_j}\Delta_k .
\end{gather*}
These are i.i.d.\ with means $W_m$, $W_h$ and $W_m-W_h$, and $W^m_j\le\Wmax$. For $\lambda>0$ define the
\emph{required saved share}
\begin{equation}\label{appN:eq-hstar}
h^*(\lambda)=\frac{W_m-1/\lambda}{W_m-W_h}=\frac{1-\lmiss/\lambda}{1-W_h/W_m}.
\end{equation}

\begin{definition}[Lossless send controls]\label{appN:def-L}
A process belongs to the class $\mathfrak L$ if it satisfies the following hypotheses.
\begin{enumerate}[label=(L\arabic*),ref=(L\arabic*),leftmargin=*,itemsep=1pt]
\item\label{appN:L1} \emph{Data.} Items~\ref{A:modelK-arr} to~\ref{A:modelK-sizes} of Definition~\ref{A:modelK} hold:
Poisson($\lambda$) fresh arrivals; $B<\infty$ bursts; a finite initial state obeying (IS) (its idle items carry a
recency order all before time~0, and its waiting and running requests precede in $\prec$ every later send); i.i.d.\
fresh turn counts $T\le K$, independent of the epochs; sizes obeying (H1) and (H2); tool times $Z_{j,k}$ that are finite
almost surely; and (P5). Fresh labels are numbered in order of arrival, and $N(t)$ counts the Poisson epochs in $(0,t]$.
\item\label{appN:L2} \emph{Engine.} Items~\ref{A:modelK-item} to~\ref{A:modelK-lru} of Definition~\ref{A:modelK} hold
for the requests that are sent. Each session has one whole-context item; the mode is keep or free; a follow-up hits iff
its own item is resident at its admission; (Inv) holds at every event state. Admission is FCFS without skipping, in the
order $\prec$ of the sends; a further admission constraint may delay the head, and no other request is admitted while
it waits. Eviction is LRU on demand with no refresh. An item enters the pool only at the completion of its request; it
leaves only by such an eviction or at its own session's next admission.
\item\label{appN:L3} \emph{Control, no refusal.} The sends obey $S_{j,1}\ge$ (arrival of $j$) and
$S_{j,k+1}\ge L_{j,k}+Z_{j,k}$ for $k<T_j$. The delay $S_{j,1}-$arrival is the \emph{gate wait}; the delay
$S_{j,k+1}-L_{j,k}-Z_{j,k}$ is \emph{parking}. A session has at most one outstanding (sent, not completed) request,
and before its first send it has neither a request nor an item. No session is refused: every arriving session stays
present until its final turn completes (it may wait for ever).
\item\label{appN:L4} \emph{Work.} Rule (C) with costs set by the turn index, as above. The total service rate obeys
$\sigma(t)\le1$ at every $t$. A request completes exactly when the service it has received reaches its work.
\item\label{appN:L5} \emph{Paths.} Almost surely the path has finitely many events in bounded time. Sends, admissions,
hit decisions and completions are random variables, and so is, for each request label $(j,k)$, the indicator that
$(j,k)$ is sent and that its send is good (defined below). The request labels form a countable set (the finitely many
initial sessions and the fresh and burst labels).
\end{enumerate}
\end{definition}

The definition puts no condition on \emph{how} the sends are chosen. They may read the history, an engine gauge, the
token counts, or nothing. Members of $\mathfrak L$ include: \modelK{} itself (no control: $S_{j,1}$ is the arrival and
$S_{j,k+1}=L_{j,k}+Z_{j,k}$), with or without an admission constraint inside the engine; the gated class $\mathfrak X_n$
(the gate delays turn~1); and, as models, rules that park turns at tool
boundaries. Two kinds of rule are \emph{not} in $\mathfrak L$: rules that refuse sessions, which violate \ref{appN:L3},
and rules that change eviction inside the engine (time-to-live pins), which violate \ref{appN:L2}.

\paragraph{Outstanding mass and good sends.} Good and bad sends are defined for follow-ups sent at an event of the path
(at a time $\ge0$); a follow-up waiting or running in the initial state has no send event and is neither. For a
follow-up $r=(i,k+1)$ sent at $S$, let $S^-$ be the event state just before its send, $s_i=x_{i,k}$ its own size, and
$\mathrm{Out}(S^-)$ the set of requests of sessions other than $i$ outstanding in $S^-$; $\mathrm{Out}_{\rm nf}(S^-)$ is
the subset of non-final requests. The send of $r$ is \emph{good} if
\begin{equation}\label{appN:eq-good}
\begin{gathered}
\textstyle\sum_{q\in\mathrm{Out}(S^-)}x_q+s_i\le\poolM\quad\text{(keep mode)},\\
\textstyle\sum_{q\in\mathrm{Out}_{\rm nf}(S^-)}x_q+s_i\le\poolM\quad\text{(free mode)},
\end{gathered}
\end{equation}
and \emph{bad} otherwise. The left side less $s_i$ is the \emph{outstanding context mass} at the send. Put
$L_M=\lfloor(\poolM-x_{\min})/x_{\min}\rfloor$.

\paragraph{Keeping up.} $Q(t)$ is the number of fresh sessions that arrived in $(0,t]$ and whose final turn has not
completed by $t$ (the fresh sessions in the system).
\begin{enumerate}[label=(St),leftmargin=*]
\item\label{appN:St} There is an event $\Omega_{\rm St}$ with $P(\Omega_{\rm St})>0$ on which there are times
$t_i\to\infty$ with $Q(t_i)/t_i\to0$.
\end{enumerate}
A remedy \emph{keeps up} at $\lambda$ if (St) holds. (St) is weak: it is rate stability along a subsequence of times,
on an event of positive probability. It holds when the admission queue of $\mathfrak X_n$ is empty at arbitrarily large
times with positive probability, which is the weak sense of Theorem~\ref{C:T3S}: at such times $Q(t_i)\le n$. It also
holds when the system is empty at arbitrarily large times with positive probability, and under rate stability
$Q(t)/t\to0$. Every negative statement below therefore rules out every one of these notions.

\subsection{Two results on the gated model}\label{appN:gated}

The proofs below use two results; they are short, and we print them here with their proofs.
\begin{proposition}[The cap ceiling]\label{appN:prop-ceiling}
In the gated model with cap $n$, in either mode, with any pool and any server with $\sigma\le1$ (the upper half of
normalized (W$_\mu$)), under (P) with Poisson($\lambda$) fresh arrivals, i.i.d.\ turn counts and i.i.d.\ tool times of
any law with mean $\bar z<\infty$, (P5), a finite initial state and finitely many bursts: if $\lambda>n/(D+W_h)$, then
almost surely the admission queue grows linearly, $\liminf_tQ(t)/t\ge\lambda-n/(D+W_h)>0$; in particular its length
tends to $+\infty$. Here $D=E[T-1]\bar z$ is a session's mean total tool time and $W_h$ its all-hit work. So the
conclusion of Theorem~\ref{C:T3S} fails there, and no theorem of that form can give a rate above $n/(D+W_h)$. The
proposition does not use Proposition~\ref{C:G1-Prop}, the pool rule, the hit rule, the memoryless property or (I).
\end{proposition}

Proposition~\ref{appN:prop-ceiling} is not new: it is the
classical asymptotic throughput bound of a closed interactive system, throughput at most $N/(Z+D)$ for $N$ users with
think time $Z$ and total service demand $D$ \citep{denning1978operational}; here $N=n$, the think time is a session's
total tool time ($D$ above) and the service demand is at least $W_h$.

\begin{proof}
Let $A(t)$ be the number of fresh sessions admitted through the gate by $t$. The gate is FCFS by arrival and fresh labels
are numbered by arrival, so the fresh sessions admitted by $t$ are the labels $1,\dots,A(t)$ (Lemma~\ref{C:G1-Lem12}(c)).
For a fresh $j$ put
\begin{equation}\label{appN:eq-yj}
Y_j=c^m_1+\sum_{k=2}^{T_j}c^h_k+\sum_{k=1}^{T_j-1}Z_{j,k}.
\end{equation}
A session admitted at $\alpha_j$ that ends at $\epsilon_j$ is active on $[\alpha_j,\epsilon_j)$, and this interval
contains the disjoint intervals $[S_{j,k},L_{j,k})$ (turn $k$ outstanding; of length at least its work, which is $\ge
c^h_k$ and $=c^m_1$ for $k=1$, because service is at rate $\le\sigma\le1$) and $[L_{j,k},S_{j,k+1})$ (of length
$Z_{j,k}$). So $\epsilon_j-\alpha_j\ge Y_j$. At most $n$ sessions are active at any time, so the active intervals of all
sessions, intersected with $[0,t]$, have total length $\le nt$. The sessions $j\le A(t)$ that have not ended by $t$ are
active at $t$, at most $n$ of them. Hence
\begin{equation}\label{appN:eq-s5}
\sum_{j\le A(t)}Y_j\ \le\ nt+n\max_{j\le A(t)}Y_j.
\end{equation}
The $Y_j$ are i.i.d.\ ((P), (P5)) with $EY_j=W_h+D<\infty$. On $\{A(t)\to\infty\}$ the strong law gives
$A(t)^{-1}\sum_{j\le A(t)}Y_j\to W_h+D$, and $\max_{j\le m}Y_j/m\to0$ almost surely (since
$\sum_mP(Y_1>\varepsilon m)<\infty$, Borel-Cantelli gives $Y_m/m\to0$). So $\limsup_tA(t)/t\le n/(W_h+D)$ almost
surely; on the complement $A(t)/t\to0$. The fresh sessions that arrived by $t$ and are not admitted are in the queue:
$Q(t)\ge N(t)-A(t)$, and $N(t)/t\to\lambda>n/(W_h+D)$. So $\liminf_tQ(t)/t\ge\lambda-n/(W_h+D)>0$ almost surely.
\end{proof}

\paragraph{Setting (CN).} The gated model $\mathfrak X_n$, keep or free mode, any pool $\poolM\ge\Emax$, with: the
server (PS), unit-rate processor sharing over the running requests, where the head is admitted at the first instant at
which $\sum_{\rm running}e+e_{\rm head}\le\poolM$ (it obeys (W), so $\mu=1$, and (I)), together with the gate rule (G);
sizes and costs that depend on the turn index only ($e_{j,k}=e_k$, $x_{j,k}=x_k$, $c^m_{j,k}=c^m_k$,
$c^h_{j,k}=c^h_k$), with (H1), (H2); Poisson($\lambda$) fresh arrivals, i.i.d.\ turn counts $T\le K$ with
$G_2=P(T\ge2)>0$, exponential tool times $Z\sim\mathrm{Exp}(\bar z)$ for all sessions (initial residuals included),
(P5); a finite initial state; finitely many bursts; the model's hit rule (App.~\ref{CN:sec}).

\begin{lemma}[No miss in free mode when $n$ full contexts fit]\label{appN:lem-free}
In $\mathfrak X_n$, free mode, any server obeying Definition~\ref{A:modelK}, (H1), (H2), with the model's hit rule, if
$n\Emax\le\poolM$, then on every path: (a) every follow-up whose previous turn completes at an event of the path (not in
the initial state) hits; (b) every request is admissible at its send: $\sum_{\rm running}e+e_q\le\poolM$ for every
request $q$ sent while the others run. Under (PS) every request is therefore admitted at its send.
\end{lemma}
\begin{proof}
(a) Let $r=(i,k+1)$, its previous turn completing at the event $L$, admitted at $A$. Suppose $i$'s item is evicted at the
admission of a request $q$ at an event $u\in(L,A)$. As in the proof of Lemma~\ref{A:ST-A1}(a) (which holds in
$\mathfrak X_n$, Proposition~\ref{C:G1-Prop}(c)), every idle item with recency before $L$ is gone when $i$'s item is
chosen, and the eviction is needed, so
\[
\textstyle\sum_{p\in\mathrm{Run}(u)}e_p+e_q+\sum_{\mathrm{Idle}_L(u)}x+s_i>\poolM,
\]
with $\mathrm{Idle}_L(u)$ the idle items inserted after $L$. Every term belongs to a session active at $u$: a running
request's session and $q$'s session have an outstanding request; $i$ is in a tool call; and in free mode an item is
inserted only at a non-final completion, so the owner of an idle item inserted after $L$ is active until its next
admission, which removes the item, and that admission has not occurred while the item is idle. Each session contributes
at most one term (as in the proof of Lemma~\ref{A:ST-A1}(a)), and $i$'s item is distinct from the others. At most $n$
sessions are active (Lemma~\ref{C:G1-Lem12}(a)), and each term is at most $\Emax$ by (H1), (H2). So the left side is at
most $n\Emax\le\poolM$, a contradiction. (b) The running requests belong to distinct active sessions other than $q$'s,
at most $n-1$, so $\sum_{\rm running}e+e_q\le n\Emax\le\poolM$; under (PS) the head is admitted at the first instant at
which this holds, which is its send, and no request waits.
\end{proof}

\subsection{A cap computed by a rule}\label{appS:sec}

This subsection proves a sharper certificate for the engine's own admission rule, the count cap of the gated class
$\mathfrak X_n$ (at most $n$ sessions under way, the others wait outside in arrival order, none is refused), and turns it
into a rule that computes a cap for a pool. Theorem~\ref{C:T3S} charges a full context $\Emax$ to every session that
can get ahead of a follow-up in the recency order. Here a session that enters during the follow-up's tool call is
charged its own size, which starts at $\bar e_1$ and grows by $g$ per follow-up (Lemma~\ref{appS:lem-room}); the number
of follow-ups that the others send during one tool call is at most geometric with ratio $(n-1)/n$, because all tool
calls are exponential with one mean; and under processor sharing the number of sessions that end early during the tool
call is dominated by a negative binomial (Proposition~\ref{appS:prop-window}). In the calibrated model, keep mode, with
exponential tool times of one mean, a gate told when a session ends and sizes on the line $\bar e_1+g(k-1)$: under
unit-rate processor sharing the caps \num{CSNSTAR300}, \num{CSNSTAR600} and \num{CSNSTAR956} chosen by the rule return
to empty (with a bounded mean return time; no stationary law is proved) at every arrival rate below
\num{CSRB300}, \num{CSRB600} and \num{CSRB956} times \lref{} at 300{,}000, 600{,}000 and 955{,}757 tokens, against
\num{T3SA300}, \num{T3SA600} and \num{T3SA956} from Theorem~\ref{C:T3S}; at every arrival rate at least
\num{CSHITB300}, \num{CSHITB600} and \num{CSHITB956} of the follow-ups hit in the long run, and the trap has probability
zero. For every unit-rate server, when the sizes and costs of a fresh session are functions of its turn count, the caps
\num{CSNA300}, \num{CSNA600} and \num{CSNA956} are stable in the weak sense below \num{CSRA300}, \num{CSRA600} and
\num{CSRA956} times \lref{} (Theorems~\ref{appS:thm-any} and~\ref{appS:thm-ps}, Corollary~\ref{appS:cor-cells}). The
rule reads the pool, the size schedule, the turn law, the mean tool time and the per-turn costs; \lref{} enters only as
the unit $W_m=1/\lmiss$. Proposition~\ref{appS:prop-limits} states what no cap can do. Every statement is about the
model; none is about an engine.

\subsubsection{Setting, hypotheses and notation}\label{appS:setting}

We use \modelK{} (Definition~\ref{A:modelK}) and the gated class $\mathfrak X_n$ (Definition~\ref{C:G1-Def11}) with
the notation of App.~\ref{appC1:t3s} and of Lemma~\ref{C:G1-Lem31}. For a follow-up $q=(i,k+1)$, $L_q$ is the completion
of $(i,k)$ and $S_q$ the send of $q$; on $(L_q,S_q)$ session $i$ is in a tool call. $\mathrm{Act}(t)$ is the set of active
sessions at $t$; $\mathrm{Adm}(L,S)$ and $\mathrm{End}(L,S)$ are the sets of sessions that pass the gate, respectively
end, in $(L,S)$. $J_q$ is the set of sessions $j\ne i$ with a request sent before $S_q$ and not completed before $L_q$,
$q^*_j$ is the latest request of $j$ sent before $S_q$, and $D^+_q=\sum_{j\in J_q}e_{q^*_j}$, as in
Lemma~\ref{A:ST-A1}. Events at one instant are taken in the order in which the model processes them, and ``in
$(L_q,S_q)$'' means after the completion of $(i,k)$ and before the send of $(i,k+1)$ in that order. Three printed facts
are used: the hit rule, if $D^+_q+x_{i,k}\le\poolM$ then $q$ hits (Lemma~\ref{A:ST-A1}(a), valid in $\mathfrak X_n$ by
Proposition~\ref{C:G1-Prop}(c)); the count, $J_q\subseteq(\mathrm{Act}(L_q)\setminus\{i\})\cup\mathrm{Adm}(L_q,S_q)$ and
$|\mathrm{Act}(L_q)|+|\mathrm{Adm}(L_q,S_q)|-|\mathrm{End}(L_q,S_q)|=|\mathrm{Act}(S_q^-)|\le n$
(Lemma~\ref{C:G1-Lem31}(ii), (iv)); and the gate, Lemma~\ref{C:G1-Lem12} (at most $n$ sessions are active; while the
queue is not empty, $n$ are; sessions pass the gate in arrival order, a queued one only at a final completion; a bounded
interval holds finitely many events).

\paragraph{Notation.} $G_k$, $c_{\min}$, $\Wmax$, $W_h$, $W_m=1/\lmiss$, $\Delta_k$, $D=E[T-1]\bar z$, $\beta_n$,
$\Omega_Q$, $\mathrm{Busy}(t)$, $\mathrm{Idle}_{\rm cap}(t)$ and $N(t)$ are those of App.~\ref{appC1:t3s};
$\mathcal T$ is the trapped event of Theorem~\ref{thm:threshold-full} (from some time on no follow-up is admitted with a
hit), and \emph{weak stability} means $P(\Omega_Q)=0$. New here:
\begin{gather*}
h_\kappa=P(T=\kappa\mid T\ge\kappa),\qquad \bar h=\max_{\kappa<K}h_\kappa,\\
n_\poolM=\lfloor\poolM/\Emax\rfloor,
\end{gather*}
and the \emph{room} of a follow-up $(\cdot,k+1)$ under the cap $n$,
\[
\rho_k(n)=\poolM-(n-1)\Emax-\bar x_k\qquad(1\le k\le K-1):
\]
what is left of the pool when each of the other $n-1$ sessions is charged a full context and the tagged session its
own item. For $n\le n_\poolM$ every room is at least $\Emax-\bar x_k\ge0$.

\paragraph{Hypotheses.} Each statement names the ones it uses.
\begin{enumerate}[label=(CP\arabic*),leftmargin=*,itemsep=1pt]
\item\label{appS:H1} (Model.) \ModelK{} with (H1), (H2), $2\le K<\infty$, $\poolM\ge\Emax$; a member of $\mathfrak X_n$
with (G), (I) and the model's hit rule.
\item\label{appS:H2} (Entrants grow linearly.) There are constants $0<\bar e_1\le\Emax$, $g>0$ and $\bar x_k\le\Emax$
such that every fresh session $j$ has $e_{j,\kappa}\le\bar e_1+g(\kappa-1)$ for $\kappa\le T_j$ and $x_{j,k}\le\bar
x_k$ (the second part is ($\bar X$) of Theorem~\ref{C:T3S}).
\item\label{appS:H3} (Any server.) The hypotheses of Theorem~\ref{C:T3S}: \ref{appS:H1}; ($\bar X$); a server of
(W$_\mu$), normalized (total rate at most 1, at least $\mu$ while a request runs); Poisson($\lambda$) fresh arrivals;
i.i.d.\ turn counts $T\le K$ with $G_2=P(T\ge2)>0$; i.i.d.\ $\mathrm{Exp}(\bar z)$ tool times, initial residuals
included; (P5); a finite deterministic initial state with $N_0$ sessions; finitely many burst sessions. $(\mathcal
F_t)$ is the filtration of Lemma~\ref{D:T1-LemR}.
\item[(TM)] (Marks.) The size vector $(e_{j,\kappa},x_{j,\kappa})_\kappa$ and the costs $(c^m_{j,\kappa},
c^h_{j,\kappa})_\kappa$ of a fresh session $j$ are fixed measurable functions of its turn count $T_j$ (for instance sizes
and costs set by the turn index, as in the calibrated model). (TM) is used only in Lemma~\ref{appS:lem-det}.
\item\label{appS:H5} (Processor sharing.) Setting (CN) of App.~\ref{appN:gated} (unit-rate processor sharing with
greedy FCFS pool admission, sizes and costs by turn index, exponential tool times of one mean for all sessions, initial
residuals included, $G_2>0$, finitely many bursts, the last at $t_B$), keep or free mode, and in addition
$e_\kappa\le\bar e_1+g(\kappa-1)$ for $\kappa\le K$ with $0<\bar e_1\le\Emax$, $g>0$; $\bar x_k=x_k$. Initial and burst
sessions are \emph{given-count} sessions, fresh ones \emph{random-count} sessions.
\item\label{appS:H6} $\bar h<1$.
\end{enumerate}
The gate must be told when a session ends (Remark~\ref{C:G1-Rem-tie}); a gate that learns of an end by a time-out is
not covered.

\paragraph{The calibrated model} (App.~\ref{appC1:proxy}) has $T=\min(\mathrm{Geometric}(1/15),60)$, so $K=60$ and
$h_\kappa=\bar h=1/15$ for $\kappa<60$; $e_k=x_k=2100+650(k-1)$ tokens, so $\bar e_1=2100$, $g=650$,
$\Emax=40{,}450$; $Z\sim\mathrm{Exp}(5\,\mathrm s)$; costs $a+bu$ by turn index; a unit-rate server. It satisfies
\ref{appS:H5}, \ref{appS:H6} and (TM). Every number of this subsection is a number of this model, not an engine
measurement.

\subsubsection{The room of a follow-up}\label{appS:room}

For a follow-up $q=(i,k+1)$ let $N_q$ be the number of follow-ups sent in $(L_q,S_q)$ by sessions other than $i$ (the
number of their tool calls that end in the window), $N^{\rm ent}_q$ the number of those sent by sessions of
$\mathrm{Adm}(L_q,S_q)$, $Y_q$ the number of sessions whose final turn completes in $(L_q,S_q)$ with an index below $K$
(\emph{early ends}), $E^{\rm old}_q$ the number of sessions of $\mathrm{Act}(L_q)\setminus\{i\}$ whose turn $K$
completes in $(L_q,S_q)$, and $E^{\rm new}_q$ the number of sessions of $\mathrm{Adm}(L_q,S_q)$ whose turn $K$
completes in $(L_q,S_q)$.

\begin{lemma}[Room: the entrant certificate]\label{appS:lem-room}
Assume \ref{appS:H1}. Let $q=(i,k+1)$ be a follow-up with $x_{i,k}\le\bar x_k$ such that every session $j$ of
$\mathrm{Adm}(L_q,S_q)$ has $e_{j,\kappa}\le\bar e_1+g(\kappa-1)$ for all $\kappa\le T_j$, with $0<\bar e_1\le\Emax$.
Then
\begin{equation}\label{appS:eq-room}
D^+_q\ \le\ (n-1)\Emax+\bar e_1\,|\mathrm{End}(L_q,S_q)|+g\,N^{\rm ent}_q .
\end{equation}
Hence $q$ hits whenever $\bar e_1\,|\mathrm{End}(L_q,S_q)|+g\,N^{\rm ent}_q\le\rho_k(n)$. This holds in keep and in free
mode and for every server.
\end{lemma}
\begin{proof}
Write $L,S$ for $L_q,S_q$. By the count, $J_q\subseteq(\mathrm{Act}(L)\setminus\{i\})\cup\mathrm{Adm}(L,S)$. A session
$j\in J_q\cap\mathrm{Act}(L)$ has $e_{q^*_j}\le\Emax$ by (H1). A session $j\in\mathrm{Adm}(L,S)$ sends turn~1 when it
passes the gate, in $(L,S)$, and then $\nu_j\ge0$ follow-ups before $S$; so $q^*_j=(j,1+\nu_j)$,
$e_{q^*_j}\le\bar e_1+g\nu_j$, and $\sum_{j\in\mathrm{Adm}(L,S)}\nu_j=N^{\rm ent}_q$. Therefore
$D^+_q\le(|\mathrm{Act}(L)|-1)\Emax+\bar e_1|\mathrm{Adm}(L,S)|+gN^{\rm ent}_q$ ($i\in\mathrm{Act}(L)$ by
Lemma~\ref{C:G1-Lem31}(i)). By the count, $|\mathrm{Adm}(L,S)|=|\mathrm{Act}(S^-)|-|\mathrm{Act}(L)|+|\mathrm{End}(L,S)|
\le(n-|\mathrm{Act}(L)|)+|\mathrm{End}(L,S)|$, and since $\bar e_1\le\Emax$ and $|\mathrm{Act}(L)|\ge1$,
$(|\mathrm{Act}(L)|-1)\Emax+\bar e_1(n-|\mathrm{Act}(L)|)\le(n-1)\Emax$. This is~\eqref{appS:eq-room}. If the stated
condition holds, then $D^+_q+x_{i,k}\le(n-1)\Emax+\rho_k(n)+\bar x_k=\poolM$, and the hit rule gives the hit.
\end{proof}

In words: a session that leaves during the tool call was already charged a full context as one of the $n-1$ others;
the session that takes its place costs only its own small context, $\bar e_1$ plus $g$ per follow-up it sends before
$S$. Corollary~\ref{C:G1-Cor32}, on which Theorem~\ref{C:T3S} rests, charges $\Emax$ for the newcomer too.

\begin{lemma}[Counts in a window]\label{appS:lem-counts}
Assume \ref{appS:H1} and $T_j\le K$ for every session. For every follow-up $q=(i,k+1)$:
\begin{enumerate}[label=(\alph*),leftmargin=*,itemsep=1pt]
\item $N^{\rm ent}_q\le N_q$;
\item $|\mathrm{End}(L_q,S_q)|=Y_q+E^{\rm old}_q+E^{\rm new}_q$, with $E^{\rm old}_q\le n-1$ and
$E^{\rm new}_q\le\lfloor N^{\rm ent}_q/(K-1)\rfloor$;
\item for an instant $t$ of the window let $N(t)$ and $F(t)$ be the numbers of tool-call ends, respectively of
non-final completions, of sessions other than $i$ in $(L_q,t]$. Then $d(t):=n-1+N(t)-F(t)\ge0$, and $d\ge1$ just before
every completion of a request of a session other than $i$ in the window.
\end{enumerate}
Consequently, with $\Phi(a,y)=\bar e_1\big(\lfloor a/(K-1)\rfloor+y\big)+g\,a$,
\begin{equation}\label{appS:eq-cost}
\bar e_1\,|\mathrm{End}(L_q,S_q)|+g\,N^{\rm ent}_q\ \le\ \bar e_1\,E^{\rm old}_q+\Phi(N_q,Y_q).
\end{equation}
\end{lemma}
\begin{proof}
(a) is clear. (b) A session that ends in the window is not $i$ and is in $\mathrm{Act}(L_q)\setminus\{i\}$ or in
$\mathrm{Adm}(L_q,S_q)$; its final turn has an index below $K$ (it is counted in $Y_q$) or equal to $K$. At most $n-1$
sessions are in $\mathrm{Act}(L_q)\setminus\{i\}$. A session of $\mathrm{Adm}(L_q,S_q)$ whose turn $K$ completes in the
window has sent its $K-1$ follow-ups in the window, so $(K-1)E^{\rm new}_q\le N^{\rm ent}_q$. (c) Let $m(t)$ be the
number of sessions other than $i$ that are in a tool call at $t$. A non-final completion of such a session raises $m$ by
one, the end of one of their tool calls lowers it by one, and nothing else changes it (a session ends at a completion,
not in a tool call; a session that passes the gate sends turn~1). So $F(t)-N(t)=m(t)-m(L_q)$ and
$d(t)=n-1-m(t)+m(L_q)$. At most $n-1$ sessions other than $i$ are active, so $m(t)\le n-1$ and $d(t)\ge0$; just before a
completion of a request of $j\ne i$, $j$ is active and not in a tool call, so $m\le n-2$ and $d\ge1$.
\eqref{appS:eq-cost} follows from (a) and (b).
\end{proof}

\subsubsection{The saturated system}\label{appS:sat}

The proofs below rest on three results on the cap as a closed network; we print them here
with their proofs. They hold under setting (CN) of App.~\ref{appN:gated}.

\begin{lemma}[Turn counts revealed at the gate\qstatus{CNLEM}{; }{}]\label{appS:lem-rep}
Under (CN), let $(\mathcal F'_t)$ be generated like the filtration of Lemma~\ref{D:T1-LemR} (the path up to $t$ and the
data revealed by $t$), except that the turn count of a random-count session is revealed at its gate admission and not
at its arrival. Let $\tau$ be an $(\mathcal F'_t)$-stopping time, and $a(\tau)$ the number of fresh sessions
gate-admitted by $\tau$, so that these are the labels $1,\dots,a(\tau)$ (Lemma~\ref{C:G1-Lem12}(c)). On
$\{\tau<\infty\}$, conditionally on $\mathcal F'_\tau$: (i) $T_{a(\tau)+1},T_{a(\tau)+2},\dots$ are i.i.d.\ with the law
of $T$; (ii) for every $\mathcal F'_\tau$-measurable finite list of tool calls not ended at $\tau$ (in progress or not
yet started), the residuals at $\tau$ are i.i.d.\ $\mathrm{Exp}(\bar z)$; (iii) the arrival epochs after $\tau$,
shifted by $\tau$, form a Poisson($\lambda$) process; and the three families are independent. The same holds when the
initial admission queue consists of random-count sessions, whose turn counts are i.i.d.\ with the law of $T$,
independent of the other data and revealed at their gate admission; they then come first in the list of (i).
\end{lemma}
\begin{proof}
\emph{Step 0 (the path does not read turn counts of sessions not yet admitted).} For an integer $a\ge0$ let $X^{[a]}$
be built by the construction of Definition~\ref{C:G1-Def11}(e) from the same data and $U$, with $T_{a+1},T_{a+2},\dots$
replaced by 1. We show by induction over events, as in the proof of Lemma~\ref{C:G1-PathMeas} (a routine induction, printed in App.~\ref{C:S-not}), that on $\{a(t)\le a\}$
the events of $X$ and $X^{[a]}$ at times $\le t$ are the same objects with the same records, apart from the turn counts
of fresh sessions not admitted, which $(\mathcal F'_t)$ does not reveal. Suppose the first $\nu$ events agree, the
$\nu$-th at a time $\le t$. A turn count enters the construction only through whether a completion of its session is
final, which decides the end of the session (hence the active set read by rule (G)), whether a tool call starts and,
in free mode, whether the item is inserted. Rule (G) reads the active set and the queue; the server (PS) reads the
running and waiting requests, their remaining works (which depend on the turn index and the hit decision only) and
their reservations (turn index only); the admission test, the hit decision and the evictions read the reservations and
the pool, whose items have sizes that depend on the turn index only. A completion is a completion of an active session,
and after the $\nu$-th event the active fresh sessions are among the labels $1,\dots,a$ on $\{a(t)\le a\}$. So the
candidates, the next arrival and the ends of the tool calls in progress are the same, and the $(\nu+1)$-th events are
the same object with the same record; if it is at a time $>t$, neither process has a further event at a time $\le t$.
Hence, on $\{a(t)\le a\}$, the $\mathcal F'$-observable path of $X$ up to $t$ is that of $X^{[a]}$, a measurable
function of the data other than $T_{a+1},T_{a+2},\dots$, and $\{a(t)=a\}=\{a^{[a]}(t)=a\}$ is measurable with respect to
those data. The same holds for the process $Y'$ of the proof of Lemma~\ref{A:LF-Lem6} (some tool times set to
$+\infty$), which is built by the same construction.

\emph{Step 1 (deterministic time and indices).} We read the proof of Lemma~\ref{A:LF-Lem6}(a) (Steps~1 to 4), which
holds for $X$ (Proposition~\ref{C:G1-Prop}(d) and the proof of Lemma~\ref{D:T1-LemR}, Step~1, also for initial tool
calls), with $P_Z=\mathrm{Exp}(\bar z)$ and $g_i=\mathbf 1_{(u_i,\infty)}$, and with two changes. Fix $\ell\ge a\ge0$ and
work on $\{N(t)=\ell,\,a(t)=a\}$. The $\sigma$-algebra $\mathcal K_\ell$ of its Step~2 is replaced by $\mathcal
K_{\ell,a}$, generated by the generators of $\mathcal K_\ell$ other than $T_{a+1},\dots,T_\ell$; and the $\sigma$-algebra
$\mathfrak G_3$ is replaced by the one generated by the epochs after $t$ and the sequence $(T_{a+1},T_{a+2},\dots)$. On
$O$ the path of $X$ up to $t$ is that of $Y'$ (Step~1 there), so by Step~0 applied to $Y'$ every generator of
$\mathcal F'_t$ equals on $O\cap\{N(t)=\ell,a(t)=a\}$ a $\mathcal K_{\ell,a}$-measurable random element, the event
$\{N(t)=\ell,a(t)=a\}\cap O$ is of this form, and the $(\varepsilon_i,\theta_i)$ are $\mathcal K_{\ell,a}$-measurable
there; Step~3 there then gives, for $A\in\mathcal F'_t$, a $\mathcal B\in\mathcal K_{\ell,a}$ that agrees with $A$ on
that event up to a null set. The three groups, $\mathcal K_{\ell,a}$, the tool times $(Z_{c_i})$ and the new
$\mathfrak G_3$, are independent by (P5) and the independent increments of the Poisson process (they use disjoint
coordinates). The computation of Step~4 there then gives, for bounded measurable $f$ of the shifted epochs and $h$ of
the sequence,
\begin{multline*}
E\Big[\mathbf 1_{A\cap\{N(t)=\ell,a(t)=a\}}\prod_i\mathbf 1\{\Gamma_{c_i}>t,R_{c_i}(t)>u_i\}f\,h\Big]\\
=e^{-\sum_iu_i/\bar z}\,E[f]\,E[h(T_1,T_2,\dots)]\\
\times P\big(A\cap\{N(t)=\ell,a(t)=a\}\cap O\big),
\end{multline*}
with $E[f]$ under a Poisson($\lambda$) process. Summing over $\ell$ and $a$ gives (i) to (iii) at a deterministic time
with deterministic indices.

\emph{Steps 2 and 3.} As in the proof of Lemma~\ref{D:T1-LemR}, with $(\mathcal F'_t)$ in place of $(\mathcal
F^Y_t)$: Step~2 decomposes over the countably many values of the indices; Step~3 approximates $\tau$ by
$\tau_m=2^{-m}\lceil2^m\tau\rceil\downarrow\tau$. By local finiteness (Lemma~\ref{C:G1-Lem12}(e)) no event lies in
$(\tau,\tau_m]$ for $m$ large, so $a(\tau_m)=a(\tau)$ and $h(T_{a(\tau_m)+1},\dots)=h(T_{a(\tau)+1},\dots)$ for $m$
large, and the limit is taken as there (first $f$, $h$ continuous in finitely many coordinates, then a monotone-class
argument). For random-count initial sessions the proof is the same, with their turn counts listed before
$T_1,T_2,\dots$; for each value of their counts the process is a member of $\mathfrak X_n$, and the counts are
independent of the other data.
\end{proof}

\paragraph{The saturated system $\Sigma_n$.} Fix a state $y$ of the gated model with at most $n$ active sessions and no
queued session (a finite deterministic initial state, Definition~\ref{C:G1-Def11}(b), with exponential tool residuals).
For $m\ge1$ let $\Sigma^{(m)}_n(y)$ be the gated model with cap $n$, no arrivals and no bursts, started from $y$ with an
initial admission queue of $m$ random-count sessions (Lemma~\ref{appS:lem-rep}). In $[0,t]$ at most $n+t/c_{\min}$
requests complete (at most $n$ are outstanding at time 0, and every other one receives its whole work, at least
$c_{\min}$, in $[0,t]$ at rate at most 1), and every gate admission after the initial run follows a final completion
(Lemma~\ref{C:G1-Lem12}(d); there are no arrivals); so at most $2n+t/c_{\min}$ gate admissions occur in $[0,t]$. Hence
for $m>2n+t/c_{\min}$ the queue of $\Sigma^{(m)}_n(y)$ is not empty on $[0,t]$, and for $m'>m$ the processes
$\Sigma^{(m)}_n(y)$ and $\Sigma^{(m')}_n(y)$ have the same events at times $\le t$ (the induction of Step~0 of
Lemma~\ref{appS:lem-rep}: rule (G) reads of the queue only whether it is empty and its head). So there is one process
$\Sigma_n(y)$ on $[0,\infty)$ that equals $\Sigma^{(m)}_n(y)$ on $[0,t]$ whenever $m>2n+t/c_{\min}$: the gated model
whose admission queue is an infinite i.i.d.\ supply of random-count sessions. It is locally finite, $n$ sessions are
active in $X(u)$ at every $u>0$ (Lemma~\ref{C:G1-Lem12}(b)), and a final completion is followed at once by the gate
admission of the next session, which sends turn~1. For $s\le t$ the $\sigma$-algebras $\mathcal F'_s$ of $\Sigma_n(y)$
and of $\Sigma^{(m)}_n(y)$, $m>2n+t/c_{\min}$, are the same. $E_\Sigma(t)$ counts the sessions of $\Sigma_n$ whose final
turn completes in $(0,t]$, $A(t)$ the gate admissions in $(0,t]$ after the initial run (so $A(t)=E_\Sigma(t)$), and
$T'_j$ the turn count of the $j$-th admitted session; the $T'_j$ are i.i.d.\ with the law of $T$
(Lemma~\ref{C:G1-Lem12}(c)).

\begin{enumerate}[label=($\Sigma$\arabic*),leftmargin=*,itemsep=1pt]
\item\label{appS:T1} \emph{Pathwise statements.} Lemma~\ref{C:G1-Lem12}(a) to (d), Lemma~\ref{C:G1-Lem31},
Corollary~\ref{C:G1-Cor32}, Lemmas~\ref{C:T3-LemS1}, \ref{C:T3-LemS2} and~\ref{C:T3-LemS3},
Proposition~\ref{C:G1-Prop}(e), Lemma~\ref{appN:lem-free} and Lemmas~\ref{appS:lem-room} and~\ref{appS:lem-counts} hold
on every path of every member of $\mathfrak X_n$ that obeys their hypotheses ((PS) obeys (I) and the model's hit rule);
each is a statement about the events at times $\le t$, for every $t$, so it holds for $\Sigma_n(y)$. In
Lemma~\ref{C:T3-LemS2}, $\mathcal R(t)$ and $\mathrm{Miss}(t)$ are taken over the follow-ups of admitted sessions and
$E(t)=E_\Sigma(t)$.
\item\label{appS:T2} \emph{Conditional statements.} Let $\tau$ be an $(\mathcal F'_t)$-stopping time of $\Sigma_n(y)$.
For an integer $t$, $\tau\wedge t$ is an $(\mathcal F'_t)$-stopping time of $\Sigma^{(m)}_n(y)$, $m>2n+t/c_{\min}$, and
on $\{\tau<t\}$, $\mathcal F'_\tau=\mathcal F'_{\tau\wedge t}$. Lemma~\ref{appS:lem-rep} for $\Sigma^{(m)}_n(y)$, and
$t\to\infty$ over the integers, give: on $\{\tau<\infty\}$, given $\mathcal F'_\tau$, the turn counts of the sessions
not admitted by $\tau$ are i.i.d.\ with the law of $T$, the residuals of every $\mathcal F'_\tau$-measurable finite list
of tool calls not ended at $\tau$ are i.i.d.\ $\mathrm{Exp}(\bar z)$, and the two families are independent. In
particular the memoryless-residual lemma (Proposition~\ref{C:G1-Prop}(d)) holds for $\Sigma_n(y)$ with $(\mathcal
F'_t)$.
\item\label{appS:T3} \emph{The idle bound in $\Sigma_n$.} Almost surely $\limsup_t\mathrm{Idle}_{\rm cap}(t)/t$ is at
most $\big(\limsup_tA(t)/t\big)\,D/(n\beta_n)$. \emph{Proof.} The first two parts of the proof of
Lemma~\ref{C:T3-LemS4} (the lengths of the idle intervals and the window counts with their strong laws) use of the
process only Lemma~\ref{C:T3-LemS3} \ref{appS:T1}, the memoryless-residual lemma at the stopping times $u_i$ and $v_i$
\ref{appS:T2} and that $u_i$, $v_i$, $\theta_i$ are stopping times; they hold for $\Sigma_n(y)$ as written.
\emph{Counting.} Let $\kappa(t)$ be the number of cap-idle intervals with $u_i\le t$. For $i\le\kappa(t)-1$ the windows
$[v_i,u_{i+1})$ are disjoint and lie in $[0,t)$, so by Lemma~\ref{C:T3-LemS3}(c)
$\sum_{i=1}^{\kappa(t)-1}m^*_i\le\mathrm{FU}(t)\le nK+\sum_{j\le A(t)+n}(T'_j-1)$ (the sessions active at time 0 send at
most $K$ follow-ups each; the $j$-th admitted session at most $T'_j-1$; the initial run admits at most $n$). If
$A(t)\to\infty$, the strong law for the i.i.d.\ $T'_j$ gives $\sum_{j\le A(t)+n}(T'_j-1)=A(t)(E[T-1]+o(1))$; with
$A(t)\le2n+t/c_{\min}$, on $\{\kappa(t)\to\infty\}$, $(\kappa(t)-1)(\beta_n+o(1))\le nK+A(t)(E[T-1]+o(1))$, so
$\limsup_t\kappa(t)/t\le(\limsup_tA(t)/t)E[T-1]/\beta_n$, and $\mathrm{Idle}_{\rm cap}(t)\le\kappa(t)(\bar z/n+o(1))$
gives the claim. If $A(t)$ stays bounded, $\mathrm{FU}(t)$ is bounded, so is $\kappa(t)$, and $\mathrm{Idle}_{\rm
cap}(t)$ is bounded almost surely, as at the end of that proof.
\item\label{appS:T4} \emph{Work.} Under (PS) the service in $[0,t]$ is $\mathrm{Busy}(t)$. As in Step~1 of the proof of
Theorem~\ref{C:T3S}, for every $w\ge0$, $\mathrm{Busy}(t)\le V^m_0+\sum_{j\le A(t)+n}\big(c^m_1+\sum_{2\le k\le
T'_j}c^h_k\big)+\sum_{q\in\mathrm{Miss}(t)}\Delta_q$, and with Lemma~\ref{C:T3-LemS2} \ref{appS:T1} this is at most
$V^m_0+w(n-1)E_\Sigma(t)+\sum_{j\le A(t)+n}\hat W_j$, where $V^m_0\le n\Wmax$ is the miss-valued remaining work of the
sessions active at time~0 and $\hat W_j$ is the function of $T'_j$ of that proof.
\end{enumerate}
A \emph{cap-idle instant} of $\Sigma_n$ is an instant at which all $n$ active sessions are in tool calls (no request is
outstanding); the cap-idle instants form the intervals $[u_i,v_i)$ of Lemma~\ref{C:T3-LemS3}(a). The \emph{discrete
state} at a cap-idle instant $u$, $\mathbf d(u)$, is the list of the $n$ active sessions with their turn index and turn
count, together with the pool (its idle items, each with its size, whether its owner is active and which slot, and its
recency rank). In $\Sigma_n$ nothing but the residuals changes during a cap-idle interval (there are no arrivals), so
$\mathbf d(u)=\mathbf d(u_i)$ for $u\in[u_i,v_i)$. With sizes by turn index the discrete states form a finite set
$\mathcal S_{n,\poolM}$: turn indices and counts are at most $K$, sizes take finitely many values, and at most
$\poolM/x_{\min}$ items are idle.

\begin{lemma}[The saturated throughput]\label{appS:lem-sat}
Under (CN), in either mode, for $\Sigma_n=\Sigma_n(y)$ from any $y$:
\begin{enumerate}[label=(\alph*),leftmargin=*,itemsep=1pt]
\item (A uniform return.) Let $\ell=2nc^m_{\max}$, with $c^m_{\max}=\max_kc^m_k$, and $q=G_2^{\,n}e^{-3n\ell/\bar z}$.
For every $(\mathcal F'_t)$-stopping time $s$, on $\{s<\infty\}$, $P(\text{some instant of }[s,s+\ell]\text{ is
cap-idle}\mid\mathcal F'_s)\ge q$. Hence $\tau(s)$, the first cap-idle instant $\ge s$, is a stopping time with
$P(\tau(s)-s>j\ell\mid\mathcal F'_s)\le(1-q)^j$, $j\ge0$, and $E[\tau(s)-s\mid\mathcal F'_s]\le\ell/q$.
\item (Classes.) Let $\tau$ be an $(\mathcal F'_t)$-stopping time at which $\Sigma_n$ is cap-idle (for instance an
entrance $u_i$, or $\tau(s)$). Given $\mathcal F'_\tau$, the path after $\tau$ is a fixed measurable function of
$\mathbf d(\tau)$ and of data independent of $\mathcal F'_\tau$ with a fixed law; so its conditional law is a kernel of
$\mathbf d(\tau)$. The discrete states at the successive entrances $u_1,u_2,\dots$ form a Markov chain on
$\mathcal S_{n,\poolM}$ with finitely many closed classes $\mathcal C_1,\dots,\mathcal C_r$ ($r\ge1$).
\item (Throughput.) For every class $\mathcal C_c$ there is $X_c>0$ such that, from every $y$, almost surely
$E_\Sigma(t)/t\to X_c$, where $c$ is the (random) class that the chain enters; and $E[E_\Sigma(t)]/t\to E[X_c]$. Put
$X_-(n,\poolM)=\min_cX_c$ and $X_+(n,\poolM)=\max_cX_c$, the \emph{saturated throughputs}.
\item (Bounds.) For every $c$ and every $w\ge0$, with $\lambda_S(n,w)$ of Theorem~\ref{C:T3S} at $\mu=1$,
\[
\lambda_S(n,w)\ \le\ X_c\ \le\ \min\Big(\frac{n}{D+W_h},\ \frac1{W_h}\Big);
\]
in free mode with $n\Emax\le\poolM$ also $X_c\ge\lambda_F(n):=\big(W_h+D/(n\beta_n)\big)^{-1}$.
\end{enumerate}
\end{lemma}
\begin{proof}
(a) Fix the state at $s$. If it is cap-idle there is nothing to prove. Otherwise at most $n$ requests are outstanding
at $s$, each with remaining work at most $c^m_{\max}$. Let $A_s$ be the event on which: the tool calls in progress at
$s$ (at most $n$) have residuals $>\ell$; the first $2n$ tool calls that start after $s$ last more than $\ell$; and the
first $n$ sessions admitted after $s$ have $T\ge2$. On $A_s$, by induction over the events in $(s,s+\ell]$: no tool call
ends in the window, so the only requests sent are the turns~1 of sessions admitted at final completions; such a turn~1
is not final, so the final completions in the window are among the at most $n$ requests outstanding at $s$; hence at
most $n$ sessions are admitted, at most $2n$ requests complete and at most $2n$ tool calls start, all covered by $A_s$.
The work to be done in the window is at most $nc^m_{\max}+nc^m_1\le\ell$. While a request is outstanding the server
works at rate 1: if some request runs, (PS) serves at total rate 1, and if none runs while one waits, (I) admits the
head at once. So all of it is done by $s+\ell$, and just after the last completion in the window all $n$ sessions are in
tool calls: a cap-idle instant in $[s,s+\ell]$. By \ref{appS:T2} at $s$, the residuals at $s$ are i.i.d.\
$\mathrm{Exp}(\bar z)$ and the turn counts of the sessions not yet admitted are i.i.d.\ with the law of $T$,
independently, given $\mathcal F'_s$; a tool call that starts later lasts more than $\ell$ with probability
$e^{-\ell/\bar z}$, independently of the past at its start (\ref{appS:T2} at the completion that starts it). So
$P(A_s\mid\mathcal F'_s)\ge e^{-3n\ell/\bar z}G_2^{\,n}=q$. $\tau(s)$ is the hitting time by a right-continuous,
piecewise-constant, adapted process with locally finitely many jumps of a set of states, hence a stopping time (the
proof of Proposition~\ref{C:G1-Prop}, ``Also used''). Apply the bound at $s,s+\ell,s+2\ell,\dots$ (stopping times) and
multiply the conditional probabilities.

(b) At $\tau$ no request is outstanding, so no residual work is in the state; the $n$ tool calls in progress are an
$\mathcal F'_\tau$-measurable list, and by \ref{appS:T2} their residuals, the turn counts of the sessions admitted later
and the tool times of the tool calls that start later are independent of $\mathcal F'_\tau$, with fixed laws. The path
after $\tau$ is built by the construction from $\mathbf d(\tau)$ and these data (rule (G), the server (PS), the hit rule
and LRU read nothing else). Hence the kernel. Each $u_{i+1}$ is a functional of the path after $u_i$, which gives the
Markov property of $(\mathbf d(u_i))_i$. A finite chain has at least one closed class and enters one almost surely.

(c) Let the chain enter $\mathcal C_c$ and fix $s^*\in\mathcal C_c$, which it visits infinitely often almost surely (a
finite closed class is recurrent). By (b), the successive visits to $s^*$ cut the path into i.i.d.\ cycles. A cycle has
finitely many entrances in mean (positive recurrence of a finite irreducible class), and the time from one entrance
$u_i$ to the next is $\ell_i$ (mean $\bar z/n$ given $\mathcal F'_{u_i}$, the proof of Lemma~\ref{C:T3-LemS4} via
\ref{appS:T2}) plus $u_{i+1}-v_i=c_{\min}+\big(\tau(v_i+c_{\min})-(v_i+c_{\min})\big)$ (no instant of
$[v_i,v_i+c_{\min})$ is cap-idle, Lemma~\ref{C:T3-LemS3}(b)), of conditional mean at most $c_{\min}+\ell/q$ by (a) at the
stopping time $v_i+c_{\min}$; so a cycle has finite mean length (optional stopping at the number of entrances in the
cycle). The requests completed in a window of length $b$ number at most $n+b/c_{\min}$, so the completions per cycle
have finite mean. The renewal-reward theorem \citep[see][Ch.~3]{ross1996stochastic} gives $E_\Sigma(t)/t\to X_c$, the
ratio of the two means, almost surely; the time to the first visit to $s^*$ is finite almost surely and does not change
the limit; and $X_c\ge\lambda_S(n,0)>0$ by (d), whose proof uses of $X_c$ only that it is this limit. Since
$E_\Sigma(t)\le n+t/c_{\min}$, bounded convergence gives the limit of the mean.

(d) \emph{Lower bound.} On the event that the chain enters $\mathcal C_c$, $A(t)/t=E_\Sigma(t)/t\to X_c$. By
\ref{appS:T4} and the strong law for the i.i.d.\ $\hat W_j$, $\limsup_t\mathrm{Busy}(t)/t\le X_cW'_n(w)$ almost surely
on that event; by \ref{appS:T3}, $\limsup_t\mathrm{Idle}_{\rm cap}(t)/t\le X_cD/(n\beta_n)$. In $\Sigma_n$, $n$ sessions
are active at every $u>0$, so outside the countable set of Proposition~\ref{C:G1-Prop}(e) \ref{appS:T1} every instant
has a running request or is cap-idle, as in Step~2 of the proof of Theorem~\ref{C:T3S}:
$t\le\mathrm{Busy}(t)+\mathrm{Idle}_{\rm cap}(t)$. Dividing by $t$: $1\le X_c(W'_n(w)+D/(n\beta_n))$. In free mode with
$n\Emax\le\poolM$, every follow-up of an admitted session has its previous turn completing at an event and hits
(Lemma~\ref{appN:lem-free}(a), \ref{appS:T1}), so $\mathrm{Miss}(t)=\emptyset$, the miss term of \ref{appS:T4} is absent
($w=0$ and $\hat W_j$ replaced by $c^m_1+\sum_{2\le k\le T'_j}c^h_k$, of mean $W_h$), and the same lines give
$1\le X_c(W_h+D/(n\beta_n))$. \emph{Upper bounds.} The proof of Proposition~\ref{appN:prop-ceiling} in $\Sigma_n$: each
admitted session $j$ that has ended is active on an interval of length at least $Y_j$ of~\eqref{appN:eq-yj} (with
$T'_j$), at most $n$ sessions are active at a time, and at most $n$ admitted sessions have not ended by $t$; so
$\sum_{j\le A(t)}Y_j\le nt+n\max_{j\le A(t)}Y_j$, and the strong law gives $X_c\le n/(D+W_h)$. And the service in
$[0,t]$ is at most $t$, while each admitted session that has ended received at least $c^m_1+\sum_{2\le k\le
T'_j}c^h_k$; so $X_cW_h\le1$.
\end{proof}

\begin{theorem}[Stability of the gated model is bracketed by the closed system]\label{appS:thm-sat}
Under (CN), in either mode, at every pool $\poolM\ge\Emax$ and for every cap $n\ge1$, let $t_*$ be the first time
$\ge t_B$ at which every given-count session has passed the gate. Then $t_*<\infty$ almost surely, with
$E[t_*-t_B\mid\mathcal F'_{t_B}]\le(n+Q(t_B))(\Wmax+K\bar z)$, and:
\begin{enumerate}[label=(\roman*),leftmargin=*,itemsep=1pt]
\item If $\lambda<X_-(n,\poolM)$, then almost surely the admission queue is empty at arbitrarily large times, and the
system returns to empty in this sense: there is a constant $C$ such that, for every $(\mathcal F'_t)$-stopping time
$t\ge t_*$ (for instance $t_0\vee t_*$ for a deterministic $t_0$), the time from $t$ to the next instant at which no
session is present has conditional mean at most $C\,(1+Q(t))$ given $\mathcal F'_t$.
\item If $\lambda>X_+(n,\poolM)$, then almost surely $Q(t)\to\infty$, and $\liminf_tQ(t)/t\ge\lambda-X_+(n,\poolM)>0$.
\end{enumerate}
$\lambda$ between $X_-$ and $X_+$ (when they differ) and the boundary are not covered. $C$ is given in the proof; it is
not usable at engine scale. No stationary law is proved.
\end{theorem}
\begin{proof}
\emph{The time $t_*$.} Let $\sigma'$ be the first time $\ge t_B$ at which every session queued at $t_B$ has passed the
gate; $t_*\le\sigma'$, since all given-count sessions have arrived by $t_B$. Before $\sigma'$ the queue is not empty, so
$n$ sessions are active (Lemma~\ref{C:G1-Lem12}(b)), and by FIFO they are sessions present at $t_B$. Outside the
countable set of Proposition~\ref{C:G1-Prop}(e), an instant of $[t_B,\sigma')$ either has a request outstanding, and
then the server works at rate 1 on the work of sessions present at $t_B$, or lies in a tool call of each of the $n$
active sessions. So $\sigma'-t_B$ is at most the remaining miss-valued work (at most $\Wmax$ each) plus the remaining
tool time of the $n+Q(t_B)$ sessions present at $t_B$. Given $\mathcal F'_{t_B}$ a session's remaining tool time is the
residual of its current tool call and at most $K-1$ later tool calls, each of mean $\bar z$
(Lemma~\ref{appS:lem-rep}(ii)).

\emph{The coupling.} For an $(\mathcal F'_t)$-stopping time $t_1\ge t_*$, let $\Sigma^{(t_1)}$ be the saturated system
started at $t_1$ from $X(t_1)$ (its queue removed), whose supply is the sessions queued at $t_1$ in order and then the
fresh labels $N(t_1)+1,N(t_1)+2,\dots$, with their own tool times. Since $t_1\ge t_*$, this supply is the random-count
sessions $a(t_1)+1,a(t_1)+2,\dots$ in order, and by Lemma~\ref{appS:lem-rep} at $t_1$, given $\mathcal F'_{t_1}$,
$\Sigma^{(t_1)}$ is $\Sigma_n(X(t_1))$ in law, and it is independent of the shifted arrival epochs after $t_1$, which it
does not read. On the event that the queue of $X$ is not empty on $[t_1,t_2]$, the paths of $X$ and $\Sigma^{(t_1)}$ on
$[t_1,t_2]$ agree: by induction over events, both have the same state, the same candidate and the same tool-call ends;
an arrival changes only the queue of $X$ (the cap is full); and at a final completion (G) admits the same head in both
(Lemma~\ref{C:G1-Lem12}(b), (d)). Every gate admission in $(t_1,t_2]$ then follows a final completion, one for one, so
\begin{equation}\label{appS:eq-Q}
Q(t)=Q(t_1)+N(t)-N(t_1)-E^{(t_1)}_\Sigma(t-t_1)
\end{equation}
for $t_1\le t\le t_2$. Let $\Omega_Q(t_1)$ be the event that the queue of $X$ is not empty at every $u\ge t_1$; on
it~\eqref{appS:eq-Q} holds for all $t\ge t_1$.

(i) \emph{The weak sense.} Let $t_1$ be rational; on $\{t_*\le t_1\}$ the stopping time $t_1\vee t_*$ equals $t_1$, and
by Lemma~\ref{appS:lem-sat}(c) for $\Sigma^{(t_1\vee t_*)}$, almost surely $E^{(t_1)}_\Sigma(s)/s\to X_c\ge X_-$ there;
with $N(t)/t\to\lambda<X_-$, \eqref{appS:eq-Q} gives $Q(t)\to-\infty$ on $\Omega_Q(t_1)\cap\{t_*\le t_1\}$, which is
impossible, so this event is null. If the queue is non-empty at every large time, it is so from some rational $t_1$ on,
and $t_*<\infty$ almost surely; so the queue is empty at arbitrarily large times almost surely.

\emph{The drift.} Let $\varepsilon=(X_--\lambda)/3$. For $s\in\mathcal S_{n,\poolM}$ let $g_s(r)$ be the mean number of
final completions in $(0,r]$ of $\Sigma_n$ started at a cap-idle instant with discrete state $s$ (a function of $s$ by
Lemma~\ref{appS:lem-sat}(b)). By Lemma~\ref{appS:lem-sat}(c), $g_s(r)/r\to E_s[X_c]\ge X_-$; the set is finite, so there
is $t_\varepsilon$ with $g_s(r)\ge(X_--\varepsilon)r-X_-t_\varepsilon$ for all $r\ge0$ and all $s$. From any state $y$ of
$\Sigma_n$, let $\tau=\tau(0)$ of Lemma~\ref{appS:lem-sat}(a); the completions in $(0,\Delta]$ are at least those after
$\tau$, and by Lemma~\ref{appS:lem-sat}(b) at $\tau$ and (a),
\begin{multline*}
E_y[E_\Sigma(\Delta)]\ \ge\ E_y\big[(X_--\varepsilon)(\Delta-\tau)-X_-t_\varepsilon\big]\\
\ge\ (X_--\varepsilon)(\Delta-\ell/q)-X_-t_\varepsilon\qquad(\Delta>0)
\end{multline*}
(when $\tau>\Delta$ the middle integrand is negative and the left side is $\ge0$). Fix $\Delta$ with
$(\lambda-X_-+\varepsilon)\Delta+(X_--\varepsilon)\ell/q+X_-t_\varepsilon\le-1$ and put
$q_0=n+1+\lceil\Delta/c_{\min}\rceil$. In $(t,t+\Delta]$ at most $n+\Delta/c_{\min}$ requests complete, so at most that
many gate admissions occur when $n$ sessions are active at $t$. Hence, for an $(\mathcal F'_t)$-stopping time $t\ge t_*$,
if $Q(t)\ge q_0$ the queue stays non-empty on $[t,t+\Delta]$, \eqref{appS:eq-Q} holds there with $t_1=t$, and by the
coupling
\begin{align*}
E[Q(t+\Delta)\mid\mathcal F'_t]&=Q(t)+\lambda\Delta-E_{X(t)}[E_\Sigma(\Delta)]\\
&\le Q(t)-1 .
\end{align*}
Always $E[Q(t+\Delta)\mid\mathcal F'_t]\le Q(t)+\lambda\Delta$. So, with $M_t$ the first $m\ge0$ with
$Q(t+m\Delta)<q_0$, $Q(t+(m\wedge M_t)\Delta)+m\wedge M_t$ is a non-negative supermartingale with respect to
$(\mathcal F'_{t+m\Delta})_m$ (the bound above at the stopping times $t+m\Delta$), and optional stopping and monotone
convergence give $E[M_t\mid\mathcal F'_t]\le Q(t)$.

\emph{Emptying.} Put $h=(q_0+n)(\Wmax+K)$ and $p=e^{-\lambda h}(1-e^{-1/\bar z})^{(q_0+n)K}$. At a stopping time
$s'\ge t_*$ with $Q(s')<q_0$, at most $q_0+n-1$ sessions are present. Let $\mathrm{Suc}$ be the event that no session
arrives in $(s',s'+h]$ and every tool call of these sessions that is in progress at $s'$ or starts later (at most
$(q_0+n)K$) lasts, from $s'$ or from its start, at most 1; by Lemma~\ref{appS:lem-rep},
$P(\mathrm{Suc}\mid\mathcal F'_{s'})\ge p$. On $\mathrm{Suc}$ the system is empty by $s'+h$: before it is empty, every
instant (outside a countable set) either has a request outstanding, and the server works at rate 1 on the work of the
present sessions (at most $(q_0+n)\Wmax$ in all), or has no request outstanding, and then every active session is in a
tool call (if the queue is not empty, $n$ are active) and the instant lies in a tool call of a present session (at most
$(q_0+n)K$ in all). Alternate: phase $k$ is a drift phase (from its start $\sigma_k$ until the first $\sigma_k+m\Delta$
with $Q<q_0$; $\sigma_1=t$) followed by an attempt of length $h$ from its end $s'_k$; phase $k+1$ occurs if attempt $k$
fails. Phase $k$ occurs with probability at most $(1-p)^{k-1}$ given $\mathcal F'_t$. The drift part of phase 1 has
conditional mean at most $\Delta Q(t)$. For $k\ge2$, $Q(\sigma_k)\le Q(s'_{k-1})+(\text{arrivals in the attempt})$, so
$E[Q(\sigma_k)\mathbf 1\{\text{phase }k\}\mid\mathcal F'_t]\le(q_0+\lambda h)(1-p)^{k-2}$, and the drift part of phase
$k$ contributes at most $\Delta(q_0+\lambda h)(1-p)^{k-2}$ to the mean (optional stopping at $\sigma_k$); the attempt of
phase $k$ contributes at most $h(1-p)^{k-1}$. Summing over $k$, the time from $t$ to the first instant with no session
present (at most the end of the first successful attempt) has conditional mean at most
$\Delta Q(t)+\big(h+\Delta(q_0+\lambda h)\big)/p\le C(1+Q(t))$, with $C=\max\big(\Delta,\ (h+\Delta(q_0+\lambda
h))/p\big)$.

(ii) \emph{Linear growth.} Fix $\varepsilon_0\in(0,c_{\min})$ and let $k=2n+K_0+1$, with $K_0$ chosen below. Let
$\zeta_1$ be the first time $\ge t_*$ at which the queue is empty, and $\zeta_{m+1}$ the first time
$\ge\zeta_m+\varepsilon_0$ at which it is empty: stopping times, all finite on the event $\Omega_Q^c$ that the queue is
empty at arbitrarily large times (recall $t_*<\infty$ almost surely). Given $\mathcal F'_{\zeta_m}$ on
$\{\zeta_m<\infty\}$: with probability $\pi_k=P(\mathrm{Poisson}(\lambda\varepsilon_0)\ge k)$, at least $k$ sessions
arrive in $(\zeta_m,\zeta_m+\varepsilon_0]$ (Lemma~\ref{appS:lem-rep}(iii)). In that window at most $n$ requests
complete (only those outstanding at $\zeta_m$: any other needs work $c_{\min}>\varepsilon_0$), so at most $2n$ gate
admissions occur, and $Q(t_1)\ge K_0+1$ at $t_1=\zeta_m+\varepsilon_0$. From then on, as long as the queue is not empty,
\eqref{appS:eq-Q} holds, so the queue is never empty again if $\inf_{s\ge0}(N'(s)-E'_\Sigma(s))>-K_0-1$, where $N'$
counts the arrivals after $t_1$ and $E'_\Sigma$ the completions of $\Sigma^{(t_1)}$. Let $\tau=\tau(t_1)$ for
$\Sigma^{(t_1)}$ (Lemma~\ref{appS:lem-sat}(a)). Before $\tau$ at most $n+(\tau-t_1)/c_{\min}$ completions occur, and
$\tau-t_1\le\ell G$ with $P(G>j\mid\mathcal F'_{t_1})\le(1-q)^j$; after $\tau$, given $\mathcal F'_\tau$, the completions
are those of $\Sigma_n$ from a cap-idle instant with discrete state $\mathbf d(\tau)$, one of finitely many, and the
arrivals after $\tau$ are an independent Poisson process (Lemma~\ref{appS:lem-rep}); since arrivals only help,
$\inf_s(N'(s)-E'_\Sigma(s))\ge-n-\ell G/c_{\min}+\min(0,I'')$, with $I''$ the infimum of the same difference for the
arrivals and completions after $\tau$. For each discrete state, $I''>-\infty$ almost surely, since the completions grow
at rate $X_c\le X_+<\lambda$ (Lemma~\ref{appS:lem-sat}(c)). Choose $K_0$ so that the infimum exceeds $-K_0-1$ with
conditional probability at least $1/2$, uniformly in the state at $t_1$. Then $P(\zeta_{m+1}<\infty\mid\mathcal
F'_{\zeta_m})\le1-\pi_k/2$ on $\{\zeta_m<\infty\}$, so $P(\Omega_Q^c)=0$. On $\Omega_Q$, \eqref{appS:eq-Q} holds from
some rational $t_1\ge t_*$ on, and $Q(t)/t\to\lambda-X_c\ge\lambda-X_+$.
\end{proof}

\subsubsection{The blind history and no look-ahead}\label{appS:blind}

Assume \ref{appS:H5}. An \emph{event} is an arrival (a Poisson epoch, or a burst at its given time), the end of a tool
call, or the completion of a request; at an event the rules of the model ((G), (PS) with its pool admission, the hit
rule, LRU) produce at the same instant the gate admissions, sends, pool admissions with their hit decisions and evictions
that follow from it. Several events can have one time (under (PS) two requests with equal remaining work and the same
rate complete together, for instance the first turns at time 0 of $\Sigma_n(y)$); they are separate events, taken in the
model's fixed order at equal times, by kind and label (item~\ref{A:modelK-con}), which is a function of the blind state,
and the second of two simultaneous completions is the candidate with delay $c_\nu=0$. The \emph{blind record} of an
event is its time, its kind, the session concerned and, for a completion, the turn index and whether it is final.
$\mathfrak B_\nu$ is the $\sigma$-field of the first $\nu$ blind records; $t_\nu$ is the time of event $\nu$ ($t_0=0$).
The turn count of a random-count session is in $\mathfrak B_\nu$ only through these flags, and a tool time only through
an end already seen. The \emph{blind state} after event $\nu$ is the state of the model without the turn counts of the
random-count sessions: the queue in order, the active sessions with their turn index and whether their request waits,
runs (with its remaining work) or they are in a tool call, and the pool. By Step~0 of the proof of
Lemma~\ref{appS:lem-rep}, the blind state after event $\nu$ is a function of the initial state and of the first $\nu$
blind records. In particular so is the \emph{candidate}: the next completion under (PS), or the next burst if it comes
first, and its delay $c_\nu\in[0,\infty]$ ($\infty$ if there is none), which is the next event unless a tool call ends or
a session arrives before it.

\begin{lemma}[Blind history]\label{appS:lem-blind}
Assume \ref{appS:H5}. For every $\nu\ge0$, conditionally on $\mathfrak B_\nu$:
\begin{enumerate}[label=(\roman*),leftmargin=*,itemsep=1pt]
\item the residuals at $t_\nu$ of the tool calls in progress after event $\nu$ are i.i.d.\ $\mathrm{Exp}(\bar z)$;
\item the tool times of the tool calls that start after event $\nu$ are i.i.d.\ $\mathrm{Exp}(\bar z)$;
\item the Poisson epochs after $t_\nu$, shifted by $-t_\nu$, form a Poisson($\lambda$) process;
\item the turn counts of the random-count sessions that have not ended are independent, and the turn count of one that
has completed $\kappa$ turns ($\kappa=0$ if it has not arrived or has not completed turn~1) has the law of $T$ given
$T>\kappa$;
\end{enumerate}
and the four families are independent of one another. Consequently, given $\mathfrak B_\nu$:
\begin{enumerate}[label=(\roman*),leftmargin=*,itemsep=1pt,start=5]
\item each tool call in progress has the same conditional probability of being the one whose end is the next event;
\item if the candidate is the completion of turn $\kappa<K$ of a random-count session, then, given $\mathfrak B_\nu$ and
given that the next event is this completion, the completion is final with probability $h_\kappa$.
\end{enumerate}
The same holds at a stopping index $\hat\nu$ (that is, $\{\hat\nu=\nu\}\in\mathfrak B_\nu$ for all $\nu$), and for the
saturated system $\Sigma_n(y)$, in which there is no family (iii).
\end{lemma}
\begin{proof}
\emph{An elementary fact.} Let $X_1,\dots,X_m$ be independent exponential variables with rates $r_1,\dots,r_m$, let
$c\in[0,\infty]$ be a constant and $\sigma=\min(c,X_1,\dots,X_m)$. For $u_l\ge0$,
$P(\sigma=c,\ X_l-c>u_l\ \forall l)=\prod_le^{-r_l(c+u_l)}=P(\sigma=c)\prod_le^{-r_lu_l}$, and for each $l^*$ and $s<c$,
$P(X_{l^*}\in ds,\ X_l-s>u_l\ \forall l\ne l^*)=\big(r_{l^*}e^{-r_{l^*}s}\prod_{l\ne l^*}e^{-r_ls}\,ds\big)\prod_{l\ne
l^*}e^{-r_lu_l}$. So, given which of $c,X_1,\dots,X_m$ attains the minimum and given $\sigma$, the excesses over $\sigma$
of the other variables are independent exponential variables with their own rates; and variables with equal rates are
equally likely to attain the minimum.

\emph{Clocks.} Write the Poisson process by its gaps, i.i.d.\ exponential with rate $\lambda$; (iii) then says that the
residual of the gap in progress is exponential with rate $\lambda$ and that the later gaps are i.i.d.\ with that law,
all independent. Call \emph{clocks in progress} after event $\nu$ the tool calls in progress and the gap in progress.

\emph{Induction.} For $\nu=0$ the statement is hypothesis \ref{appS:H5}: $\mathfrak B_0$ is trivial, the initial
residuals are i.i.d.\ $\mathrm{Exp}(\bar z)$, the tool times, the gaps and the turn counts of the fresh sessions are
independent with their laws. Assume it for $\nu$. Given $\mathfrak B_\nu$ the delay to event $\nu+1$ is
$\sigma=\min(c_\nu,X)$, where $X$ are the residuals of the clocks in progress, independent exponentials by (i) and
(iii), and $c_\nu$ and the list of clocks are $\mathfrak B_\nu$-measurable. Record $\nu+1$ is a function of the blind
state, of $\sigma$, of which clock or candidate attains the minimum and, when the event is the completion of a turn
$\kappa<K$ of a random-count session $j$, of $\mathbf 1\{T_j=\kappa\}$. By the elementary fact applied conditionally on
$\mathfrak B_\nu$, given $\sigma$ and the minimizer the residuals of the other clocks in progress are again independent
exponentials with their rates; they stay independent of the families (ii) and (iv) and of the later gaps, which are
independent of $X$ given $\mathfrak B_\nu$. Now update. If the gap ended, a new gap starts; it is the first of the later
gaps, a fresh exponential variable; the session that arrives is a random-count session with $\kappa=0$, already in
family (iv). If a tool call ended, no new variable is read. If the candidate is a burst, its sessions are given-count
sessions and nothing random is read. If the candidate is a completion of turn $\kappa$ of session $j$: when $j$ is a
given-count session or $\kappa=K$, whether it is final is a function of the blind state; otherwise it is final if and
only if $T_j=\kappa$, and by (iv) for $\nu$, $T_j$ has the law of $T$ given $T\ge\kappa$ and is independent of $X$ and of
the other families, so given $\mathfrak B_\nu$, $\sigma$ and the minimizer the completion is final with probability
$h_\kappa$ (this is (vi)); given that it is not final, $T_j$ has the law of $T$ given $T>\kappa$, still independent of
the rest, and a tool call of $j$ starts, whose tool time is the first unused one of family (ii) (the tool times are
indexed by request; which one is used is read from the blind state), a fresh $\mathrm{Exp}(\bar z)$ variable that joins
the clocks in progress; given that it is final, $j$ leaves family (iv). In each case the conditional law given
$\mathfrak B_{\nu+1}=\mathfrak B_\nu\vee\sigma(\text{record }\nu+1)$ is the one stated for $\nu+1$. (v) follows from (i),
(iii) and the elementary fact.

\emph{Stopping index; $\Sigma_n(y)$.} For $A\in\mathfrak B_{\hat\nu}$, $A\cap\{\hat\nu=\nu\}\in\mathfrak B_\nu$; apply the
statement for each $\nu$. After $\nu$ events at most $n+\nu$ sessions have passed the gate, so the first $\nu$ events of
$\Sigma_n(y)$ are those of $\Sigma^{(m)}_n(y)$ for $m>n+\nu$, a member of the class with no arrivals and an initial queue
of $m$ random-count sessions; the induction applies to it with no gap.
\end{proof}

\paragraph{No look-ahead for any server.} The construction of \modelK{} (item~\ref{A:modelK-con}) reads: after the
$m$-th event the server fixes, as a measurable function of $(\mathcal E_m,U)$ defined on every history, a candidate
endogenous event (an admission with its hit decision and evictions, or a completion); the $(m+1)$-th event is the
earliest of the candidate, the next arrival (fresh or burst) and the next end of a tool call in progress; objects at
equal times are ordered by a fixed strict total order (by kind and label). $\mathcal E_m$ holds the first $m$ events and
the data revealed at them: at an arrival the turn count and the size vector of the session, at the send of a turn the
tool time that has just ended. Every server of (W$_\mu$) is a server of this construction (its rates are
non-anticipating).

\begin{lemma}[No look-ahead]\label{appS:lem-det}
Assume \ref{appS:H3} and (TM). Let $\tau$ be an $(\mathcal F_t)$-stopping time, $I_\tau$ the list of the tool calls in
progress at $\tau$, and $R_{\min}(\tau)\in(0,\infty]$ the least of their residuals ($\infty$ if the list is empty).
There are an $\mathcal F_\tau$-measurable random element $Z_\tau$ and a measurable map $\Psi$ such that
$C_\tau:=\Psi(Z_\tau,\Pi_\tau)\in(0,\infty]$ ($\Pi_\tau$ as in Lemma~\ref{D:T1-LemR}, marked by turn counts) has, on
$\{\tau<\infty\}$:
\begin{enumerate}[label=(\alph*),leftmargin=*,itemsep=1pt]
\item if $C_\tau<R_{\min}(\tau)$, the first instant after $\tau$ at which a tool call starts is $\tau+C_\tau$, and no
tool call of $I_\tau$ ends in $(\tau,\tau+C_\tau]$;
\item if $C_\tau\ge R_{\min}(\tau)$, no tool call starts in $(\tau,\tau+R_{\min}(\tau))$;
\item conditionally on $\mathcal F_\tau$, on $\{\tau<\infty\}$, the residuals of the tool calls of $I_\tau$ are i.i.d.\
$\mathrm{Exp}(\bar z)$ and independent of $(Z_\tau,\Pi_\tau)$, hence of $C_\tau$; almost surely no two of them are equal,
none equals $C_\tau$, and none equals $T-\tau$ for any time $T$ of an appended event below.
\end{enumerate}
\end{lemma}
\begin{proof}
Let $m_\tau$ be the number of events at times $\le\tau$ (finite almost surely, Lemma~\ref{A:LL-FactLF}); then
$Z_\tau:=(m_\tau,\mathcal E_{m_\tau},U,\tau)$ is $\mathcal F_\tau$-measurable (the generators of $\mathcal F_\tau$ include
$U$, the turn counts and size vectors of the sessions arrived by $\tau$, and the path up to $\tau$).

\emph{The frozen continuation.} Define histories $\hat{\mathcal E}_m$, $m\ge m_\tau$, by $\hat{\mathcal
E}_{m_\tau}=\mathcal E_{m_\tau}$ and: given $\hat{\mathcal E}_m$, evaluate the server's candidate on $(\hat{\mathcal
E}_m,U)$ (it is defined on every history), take the next arrival after the last time of $\hat{\mathcal E}_m$ from
$\tau+\Pi_\tau$ and the deterministic burst schedule, with the data that the model reveals at an arrival (by (TM) the
size vector and costs are functions of the mark $T$), take \emph{no} tool-call end, choose the earliest with the model's
order at equal times, and append it. This defines a sequence $\hat e_{m_\tau+1},\hat e_{m_\tau+2},\dots$ of appended
events, one for each $m$; their times are non-decreasing and may accumulate at a finite time. Let $\tau+C_\tau$ be the
time of the first appended event that is a non-final completion (the start of a tool call), and $C_\tau=\infty$ if no
appended event is one; in particular $C_\tau=\infty$ when the appended times accumulate before any start. Every step is
a measurable map of $(Z_\tau,\Pi_\tau)$; this defines $\Psi$, and every appended time is a measurable function of
$(Z_\tau,\Pi_\tau)$. All appended events are after $\tau$ (events at times $\le\tau$ are in $\mathcal E_{m_\tau}$), so
$C_\tau>0$.

\emph{Coupling.} Let $e_m$ be the actual events. If $e_{m_\tau+1},\dots,e_m$ coincide with the appended events
$\hat e_{m_\tau+1},\dots,\hat e_m$, then the actual candidate after $e_m$ is the frozen one (same history, same $U$),
the actual next arrival is the frozen one (the arrivals after $\tau$ are $\tau+\Pi_\tau$ and the bursts), so $e_{m+1}$ is
either the end of a tool call or $\hat e_{m+1}$. Before the first actual start after $\tau$, the tool calls in progress
are those of $I_\tau$, which end at times $\ge\tau+R_{\min}(\tau)$. If the appended times accumulate at a time below
$\tau+R_{\min}(\tau)$, then by this induction the actual events coincide with all of them (none is a start, none is
an end), and the actual path has infinitely many events in a bounded interval; this is a null set
(Lemma~\ref{A:LL-FactLF}). If they accumulate at a time $\ge\tau+R_{\min}(\tau)$ before any start, then $C_\tau=\infty$
and case (b) below applies unchanged.

(a) Let $C_\tau<R_{\min}(\tau)$ and let $\hat e_{m^*}$ be the appended start at $\tau+C_\tau$; the appended events up to
$m^*$ are finitely many, at times $\le\tau+C_\tau<\tau+R_{\min}(\tau)$. By induction on $m\le m^*$, $e_m=\hat e_m$: no
tool call has started after $\tau$ before $e_m$ (the earlier $\hat e$ are not starts) and the tool calls of $I_\tau$ end
after the time of $\hat e_m$ (strictly, by the no-tie statement of (c), up to a null set). So the first actual start
after $\tau$ is at $\tau+C_\tau$, and no tool call of $I_\tau$ ends in $(\tau,\tau+C_\tau]$.

(b) Let $C_\tau\ge R_{\min}(\tau)$ and suppose an actual start at a time $s<\tau+R_{\min}(\tau)$; take the first, the
event $e_{m'}$. The actual events $e_{m_\tau+1},\dots,e_{m'}$ are at times $\le s<\tau+R_{\min}(\tau)$, so none is the end
of a tool call, and by the coupling they are $\hat e_{m_\tau+1},\dots,\hat e_{m'}$. Then $\hat e_{m'}$ is an appended
start at time $s<\tau+C_\tau$, against the definition of $C_\tau$.

(c) Lemma~\ref{D:T1-LemR} (read for a member of $\mathfrak X_n$ by Proposition~\ref{C:G1-Prop}(d)) with the list
$I_\tau$ gives, for $A\in\mathcal F_\tau$, $u_l\ge0$ and bounded measurable $f$,
$E[\mathbf 1_{A\cap\{\tau<\infty\}}\prod_l\mathbf 1\{R_l(\tau)>u_l\}f(\Pi_\tau)]=e^{-\sum_lu_l/\bar z}E[\mathbf
1_{A\cap\{\tau<\infty\}}f(\Pi_\tau)]$ (both sides of~\eqref{D:T1-eqR} equal $e^{-\sum_lu_l/\bar z}E[f(\Pi)]
P(A\cap\{\tau<\infty\})$, the events $O_l(\tau)$ holding for the tool calls of $I_\tau$; take $u=0$ for the right side).
Applied to $A\cap\{Z_\tau\in B\}\in\mathcal F_\tau$, it holds for $h(Z_\tau,\Pi_\tau)=\mathbf 1_B(Z_\tau)f(\Pi_\tau)$, and
by the monotone class theorem for every bounded measurable $h(Z_\tau,\Pi_\tau)$. So, given $\mathcal F_\tau$, the
residuals are i.i.d.\ $\mathrm{Exp}(\bar z)$ and independent of $(Z_\tau,\Pi_\tau)$, hence of $C_\tau$ and of the
countably many appended times. The residuals have a continuous law, so almost surely no two of them are equal and none
equals $C_\tau$ or any appended time less $\tau$ (a countable union of null events).
\end{proof}

\subsubsection{The window bound}\label{appS:window}

Let $q_n=(n-1)/n$. Let $\tilde N$ have the geometric law $P(\tilde N=a)=q_n^{\,a}/n$, $a\ge0$, and let
$\xi_1,\xi_2,\dots$ be i.i.d.\ coins, independent of $\tilde N$, with $P(\xi=1)=\bar h$. For an integer $r\ge0$ let
$\mathrm{NB}(r)$ be the number of ones before the $r$-th zero of the coin sequence ($\mathrm{NB}(0)=0$), and put
$\tilde Y=\mathrm{NB}(n-1+\tilde N)$. For a real $c$ define
\begin{gather*}
\tau_n(c)=P\big(\Phi(\tilde N,\tilde Y)>c\big),\\
\pi_n(c)=P\big(g\tilde N>c\big)=\begin{cases}q_n^{\,\lfloor c/g\rfloor+1},&c\ge0,\\ 1,&c<0.\end{cases}
\end{gather*}
For $c\ge0$, $\tau_n(c)=\sum_{a=0}^{\lfloor c/g\rfloor}\frac{q_n^{\,a}}n\,P\big(\mathrm{NB}(n-1+a)>\lfloor(c-ga)/\bar
e_1\rfloor-\lfloor a/(K-1)\rfloor\big)+q_n^{\,\lfloor c/g\rfloor+1}$, a finite sum of negative binomial tails
($P(\mathrm{NB}(r)=y)=\binom{y+r-1}{y}\bar h^y(1-\bar h)^r$); $\tau_n(c)=1$ for $c<0$; $\tau_n$ is nonincreasing;
$\pi_n\le\tau_n$; $\tau_n(c)<1$ for $c\ge0$; $\tau_1(c)=\pi_1(c)=0$ for $c\ge0$. Both functions depend on $n$, $K$,
$\bar h$, $\bar e_1$ and $g$ only: not on the costs, not on $\bar z$.

\begin{proposition}[Window bound]\label{appS:prop-window}
\begin{enumerate}[label=(\alph*),leftmargin=*,itemsep=1pt]
\item (Any server.) Assume \ref{appS:H3} and (TM). Let $L$ be an $(\mathcal F_t)$-stopping time and $i$ an $\mathcal
F_L$-measurable session such that, on $\{L<\infty\}$, a tool call of $i$ starts at $L$ (for instance $L$ the start of
the tool call after turn $k$ of a fixed session, or of the $a$-th tool call started from a slot,
Sec.~\ref{appS:slots}); let $N$ be the number of tool calls of other sessions that end before it does. Then on
$\{L<\infty\}$, $P(N\ge a\mid\mathcal F_L)\le q_n^{\,a}$ for every integer $a\ge0$; so $P(gN>c\mid\mathcal
F_L)\le\pi_n(c)$ for every real $c$.
\item (Processor sharing.) Assume \ref{appS:H5}, \ref{appS:H6}. Let $\nu_g$ be the first event index at which every
burst has occurred and every given-count session has ended (a stopping index for $(\mathfrak B_\nu)$: both facts are read
from the records). Let $\hat\nu$ be a stopping index for $(\mathfrak B_\nu)$ such that, on $\{\hat\nu<\infty\}$, event
$\hat\nu$ is the completion of a non-final turn $k$ of a session $i$, so that it opens the window of the follow-up
$q=(i,k+1)$. Then for every integer $\theta\ge0$ and every real $c$, on $\{\nu_g\le\hat\nu<\infty\}$ (an event of
$\mathfrak B_{\hat\nu}$),
\[
P\big(\bar e_1\theta+\Phi(N_q,Y_q)>c\ \big|\ \mathfrak B_{\hat\nu}\big)\ \le\ \tau_n(c-\bar e_1\theta),
\]
with $\theta$ and $c$ allowed to be $\mathfrak B_{\hat\nu}$-measurable. The same holds in $\Sigma_n(y)$.
\end{enumerate}
\end{proposition}
\begin{proof}
(b) Put $c'=c-\bar e_1\theta$; if $c'<0$ there is nothing to prove. For integers $a,y,d\ge0$ let
$U(a,y,d)=P\big(\Phi(a+\tilde N,\ y+\mathrm{NB}(d+\tilde N))>c'\big)$.
\emph{(U1)} $U$ is nondecreasing in $a$, in $y$ and in $d$, and $U(a,y,d)=1$ if $\Phi(a,y)>c'$: $\Phi$ is nondecreasing
in both arguments and $r\mapsto\mathrm{NB}(r)$ is nondecreasing on every coin sequence.
\emph{(U2)} For $d\ge1$ and $0\le h\le\bar h$: $h\,U(a,y+1,d)+(1-h)\,U(a,y,d-1)\le U(a,y,d)$. Indeed, as
$d+\tilde N\ge1$, $\mathrm{NB}(d+\tilde N)=1+\mathrm{NB}'(d+\tilde N)$ if $\xi_1=1$ and $=\mathrm{NB}'(d-1+\tilde N)$ if
$\xi_1=0$, where $\mathrm{NB}'$ is built on $(\xi_2,\xi_3,\dots)$, which together with $\tilde N$ has the law of the
original pair and is independent of $\xi_1$; so $U(a,y,d)=\bar h\,U(a,y+1,d)+(1-\bar h)\,U(a,y,d-1)$, and by (U1)
$U(a,y+1,d)\ge U(a,y,d-1)$, so lowering the weight of the first term from $\bar h$ to $h$ does not raise the sum.
\emph{(U3)} For $0\le m\le n-1$: $\frac1{m+1}\mathbf 1\{\Phi(a,y)>c'\}+\frac m{m+1}U(a+1,y,d+1)\le U(a,y,d)$. Indeed
$P(\tilde N=0)=1/n$ and, given $\tilde N\ge1$, $\tilde N-1$ has the law of $\tilde N$ and is independent of the coins,
so $U(a,y,d)=\frac1nP(\Phi(a,y+\mathrm{NB}(d))>c')+q_nU(a+1,y,d+1)\ge\frac1n\mathbf 1\{\Phi(a,y)>c'\}+q_nU(a+1,y,d+1)$;
by (U1), $U(a+1,y,d+1)\ge\mathbf 1\{\Phi(a,y)>c'\}$, and $m/(m+1)\le q_n$, so moving weight from the larger term to the
smaller one gives the claim.

\emph{The chain.} Work on $\{\nu_g\le\hat\nu<\infty\}$, write $\nu_0=\hat\nu$ and $\nu_1$ for the index of the event at
which the tool call of $i$ ends (the send of $q$), finite by Lemma~\ref{C:G1-Lem12}(e). For $\nu_0\le\nu<\nu_1$ let
$(N_\nu,Y_\nu,d_\nu)$ be the values after event $\nu$ of the counts of Lemma~\ref{appS:lem-counts} ($N$ and $d$ of its
part (c), and the number of early ends so far), so that $(N_{\nu_0},Y_{\nu_0},d_{\nu_0})=(0,0,n-1)$, and put
$V_\nu=U(N_\nu,Y_\nu,d_\nu)$ for $\nu_0\le\nu<\nu_1$ and $V_\nu=\mathbf 1\{\Phi(N_q,Y_q)>c'\}$ for $\nu\ge\nu_1$. $V_\nu$
is $\mathfrak B_\nu$-measurable with values in $[0,1]$. We show $E[V_{\nu+1}\mid\mathfrak B_\nu]\le V_\nu$ on
$\{\nu_0\le\nu\}$. On $\{\nu\ge\nu_1\}$ it is an equality. On $\{\nu_0\le\nu<\nu_1\}\in\mathfrak B_\nu$ session $i$ is
in a tool call, as are $m\le n-1$ other sessions, and by Lemma~\ref{appS:lem-blind} the next event is, given
$\mathfrak B_\nu$: (1) the end of one of the $m+1$ tool calls in progress, each with the same probability; if it is that
of $i$, then $\nu+1=\nu_1$ and $V_{\nu+1}=\mathbf 1\{\Phi(N_\nu,Y_\nu)>c'\}$; otherwise $(N,Y,d)$ becomes
$(N_\nu+1,Y_\nu,d_\nu+1)$; (2) an arrival, which leaves $(N,Y,d)$ unchanged; or (3) the candidate, which after $\nu_g$
is the completion of a turn $\kappa$ of a random-count session other than $i$; then $d_\nu\ge1$
(Lemma~\ref{appS:lem-counts}(c)); if $\kappa=K$ the completion is final and is counted in $E^{\rm old}_q$ or
$E^{\rm new}_q$, and $(N,Y,d)$ is unchanged; if $\kappa<K$ it is final with conditional probability $h_\kappa\le\bar h$
(Lemma~\ref{appS:lem-blind}(vi)), in which case $(N,Y,d)$ becomes $(N_\nu,Y_\nu+1,d_\nu)$, and otherwise it becomes
$(N_\nu,Y_\nu,d_\nu-1)$. By (U3) in case (1), trivially in case (2) and by (U2) in case (3), the conditional mean of
$V_{\nu+1}$ given $\mathfrak B_\nu$ and the case is at most $U(N_\nu,Y_\nu,d_\nu)=V_\nu$. So $(V_{\nu_0+b})_{b\ge0}$ is a
bounded supermartingale for $(\mathfrak B_{\nu_0+b})_b$ ($\nu_0$ is a stopping index), it is constant from
$b=\nu_1-\nu_0$ on, and by bounded convergence $P(\Phi(N_q,Y_q)>c'\mid\mathfrak B_{\nu_0})=\lim_bE[V_{\nu_0+b}\mid
\mathfrak B_{\nu_0}]\le V_{\nu_0}=U(0,0,n-1)=\tau_n(c')$. In $\Sigma_n(y)$ the proof is the same without case (2).

(a) Let $f(a')=\min(1,q_n^{\,a-a'})=P(a'+\tilde N\ge a)$; as in (U3), $\frac1{m+1}\mathbf 1\{a'\ge
a\}+\frac m{m+1}f(a'+1)\le f(a')$ for $0\le m\le n-1$. Let $S$ be the end of the tool call of $i$, $\tau_0=L$ and, while
$\tau_b<S$, let $\tau_{b+1}$ be the first instant after $\tau_b$ at which a tool call in progress at $\tau_b$ ends or a
tool call of another session starts. These are $(\mathcal F_t)$-stopping times, $S$ is one of them
(Lemma~\ref{C:G1-Lem12}(e)), and every end of a tool call of another session before $S$ is one of them (a tool call that
starts after $\tau_b$ starts at $\tau_{b+1}$ at the earliest). At $\tau_b<S$ let $m_b\le n-1$ be the number of other
sessions in a tool call. By Lemma~\ref{appS:lem-det} at $\tau=\tau_b$ (so $I_{\tau_b}$ is the list of these $m_b+1$
tool calls), given $\mathcal F_{\tau_b}$ their residuals are i.i.d.\ $\mathrm{Exp}(\bar z)$ and independent of
$C_{\tau_b}$, almost surely pairwise distinct and distinct from $C_{\tau_b}$; and
$\tau_{b+1}=\tau_b+\min(C_{\tau_b},R_{\min}(\tau_b))$ is the end of the tool call with the least residual if that
residual is below $C_{\tau_b}$ (part (b) of the lemma: no tool call starts before it), and the start of a new tool call,
with no end of a tool call of $I_{\tau_b}$ at or before it, otherwise (part (a)). Given $\mathcal F_{\tau_b}$ and
$C_{\tau_b}$, the index of the least of $m_b+1$ i.i.d.\ exponential variables is uniform and independent of their
minimum, so each of the $m_b+1$ tool calls has the same conditional probability of ending at $\tau_{b+1}$, at most
$1/(m_b+1)$. With $N_b$ the number of ends of tool calls of other sessions in $(L,\tau_b]$, the sequence equal to
$f(N_b)$ while $\tau_b<S$ and to $\mathbf 1\{N\ge a\}$ from $S$ on is therefore a bounded supermartingale along
$(\mathcal F_{\tau_b})_b$, and $P(N\ge a\mid\mathcal F_L)\le f(0)=q_n^{\,a}$. Finally $\{gN>c\}=\{N\ge\lfloor
c/g\rfloor+1\}$ for $c\ge0$.
\end{proof}

\subsubsection{A strong law over slots}\label{appS:slots}

Give every active session a \emph{slot} in $\{1,\dots,n\}$: the least free one when it passes the gate, kept until it
ends. For a slot $\ell$ and $a\ge1$ let $L^{\ell,a}$ be the start of the $a$-th tool call started from slot $\ell$
($L^{\ell,a}=\infty$ if there is none) and $q(\ell,a)$ the follow-up it precedes, so that $L_{q(\ell,a)}=L^{\ell,a}$.
$L^{\ell,a}$ is a stopping time for $(\mathcal F_t)$ and, in event indices, a stopping index for $(\mathfrak B_\nu)$
under \ref{appS:H5}: slot assignments, gate passages and tool-call starts are read from the path, respectively from the
blind records. Every tool call ends almost surely (exponential tool times), so $q(\ell,a)$ is sent at
$S_{q(\ell,a)}<\infty$ when $L^{\ell,a}<\infty$.

\begin{lemma}[Strong law over slots]\label{appS:lem-slots}
Assume \ref{appS:H1}. Let $(\mathcal H_\cdot)$ be $(\mathcal F_t)$, or the blind history $(\mathfrak B_\nu)$ under
\ref{appS:H5}. For each slot $\ell$ and $a\ge1$, on $\{L^{\ell,a}<\infty\}$ let $\zeta^{\ell,a}\in[0,1]$ be measurable
with respect to the history at $S_{q(\ell,a)}$ and $w^{\ell,a}\in[0,\bar w]$, $p^{\ell,a}$ measurable with respect to the
history at $L^{\ell,a}$, with $E[\zeta^{\ell,a}\mid\mathcal H_{L^{\ell,a}}]\le p^{\ell,a}$; write $\zeta_q,w_q,p_q$ for
$q=q(\ell,a)$. Then almost surely, on the event that infinitely many follow-ups are sent, with $R_m$ the set of the first
$m$ follow-ups in the order of their sends,
\[
\limsup_{m\to\infty}\ \frac1m\sum_{q\in R_m}w_q\,(\zeta_q-p_q)\ \le\ 0 .
\]
\end{lemma}
\begin{proof}
Fix a slot $\ell$. The windows of its follow-ups are ordered: $S_{q(\ell,a)}$ is not after $L_{q(\ell,a+1)}$, because
the next follow-up of the slot is the next one of the same session, whose window starts at the completion of the request
sent at $S_{q(\ell,a)}$, or the first one of a later session of the slot, which passed the gate after the former session
ended. Put $X_a=\mathbf 1\{L^{\ell,a}<\infty\}\,w_q(\zeta_q-E[\zeta_q\mid\mathcal H_{L^{\ell,a}}])$ for $q=q(\ell,a)$
(so $X_a=0$ if the slot starts fewer than $a$ tool calls). With $\mathcal G_a$ the history at the stopping time
$S^{\ell,a}:=S_{q(\ell,a)}$ ($=\infty$ when $L^{\ell,a}=\infty$), $X_a$ is $\mathcal G_a$-measurable
($\{L^{\ell,a}<\infty\}$ and $w_q$ are in the history at $L^{\ell,a}\le S^{\ell,a}$), $|X_a|\le\bar w$, and
$E[X_a\mid\mathcal H_{L^{\ell,a}}]=0$ since $\{L^{\ell,a}<\infty\}\in\mathcal H_{L^{\ell,a}}$; as $S^{\ell,a-1}\le
L^{\ell,a}$, $\mathcal G_{a-1}\subseteq\mathcal H_{L^{\ell,a}}$ and $E[X_a\mid\mathcal G_{a-1}]=0$. So $\sum_aX_a/a$ is
a martingale bounded in $L^2$; it converges almost surely, and Kronecker's lemma gives $\frac1A\sum_{a\le A}X_a\to0$
almost surely \citep[see][Ch.~12]{williams1991probability}. Let $A_\ell(m)$ be the number of follow-ups of slot $\ell$
in $R_m$. Then $\sum_{q\in R_m}w_q(\zeta_q-p_q)\le\sum_\ell\sum_{a\le A_\ell(m)}X_a$; for each $\ell$ the inner sum is
bounded if $A_\ell(m)$ stays bounded and is $o(A_\ell(m))=o(m)$ otherwise.
\end{proof}

\subsubsection{Any unit-rate server: weak stability}\label{appS:any}

\begin{theorem}[Count cap, any server]\label{appS:thm-any}
Assume \ref{appS:H2}, \ref{appS:H3}, (TM). For integers $\theta_k\ge0$, $1\le k\le K-1$, put
$c_k=\rho_k(n)-\bar e_1\theta_k$, $\mathcal K=\{k:c_k\ge0\}$,
\begin{multline*}
m^A_n(\theta)=(n-1)\max_{k\in\mathcal K}\frac{\Delta_{k+1}}{\theta_k+1}\\
+\sum_{k\in\mathcal K}G_{k+1}\Delta_{k+1}\,\pi_n(c_k)+\sum_{k\notin\mathcal K}G_{k+1}\Delta_{k+1},
\end{multline*}
\[
\lambda_A(n,\theta)=\Big(\frac{W_h+m^A_n(\theta)}{\mu}+\frac{D}{n\beta_n}\Big)^{-1}
\]
(the maximum is $0$ if $\mathcal K$ is empty).
\begin{enumerate}[label=(\roman*),leftmargin=*,itemsep=1pt]
\item If $\lambda<\lambda_A(n,\theta)$ for some $\theta$, the gated model is stable in the weak sense: $P(\Omega_Q)=0$.
\item At every $\lambda>0$, almost surely on the event $E_\infty$ that infinitely many fresh sessions end, the share of
misses among the first $m$ follow-ups sent has upper limit at most
\begin{multline*}
\varepsilon^A_n(t)=\frac1{E[T-1]}\Big(\frac{n-1}{t+1}\\
+\sum_{k=1}^{K-1}G_{k+1}\,\pi_n\big(\rho_k(n)-\bar e_1t\big)\Big)
\end{multline*}
for every integer $t\ge0$; if $\varepsilon^A_n(t)<1$ for some $t$, then $P(\mathcal T\cap E_\infty)=0$.
\end{enumerate}
\end{theorem}
\begin{proof}
Call a follow-up \emph{regular} if its session is fresh and every session that passes the gate in its window is fresh.
The others are finitely many: the initial and burst sessions send finitely many follow-ups, and the instant at which one
of them passes the gate lies in the windows of at most $n-1$ follow-ups. Let $q=(i,k+1)$ be regular. By
Lemma~\ref{appS:lem-room} with \ref{appS:H2}, and $N^{\rm ent}_q\le N_q$, if $q$ misses then
$\bar e_1|\mathrm{End}(L_q,S_q)|+gN_q>\rho_k(n)$; so for $k\in\mathcal K$ either $|\mathrm{End}(L_q,S_q)|\ge\theta_k+1$
or $gN_q>c_k$.

\emph{Miss work.} Let $\mathcal R(t)$ be the set of follow-ups sent by $t$ and $\mathrm{Miss}(t)$ those of them that
miss. With $\mathcal R_{\rm in}(t)=\{q\in\mathcal R(t):k_q\in\mathcal K\}$ and $\mathcal R_{\rm out}(t)=\mathcal
R(t)\setminus\mathcal R_{\rm in}(t)$,
\begin{multline*}
\sum_{q\in\mathrm{Miss}(t)}\Delta_q\ \le\ C_0+\sum_{q\in\mathcal R_{\rm out}(t)}\Delta_q\\
+\sum_{q\in\mathcal R_{\rm in}(t)}\frac{\Delta_q}{\theta_{k_q}+1}\,|\mathrm{End}(L_q,S_q)|\\
+\sum_{q\in\mathcal R_{\rm in}(t)}\Delta_q\,\mathbf 1\{gN_q>c_{k_q}\},
\end{multline*}
with $C_0$ the miss work of the follow-ups that are not regular, $q=(i_q,k_q+1)$ and $\Delta_q=\Delta_{k_q+1}$. The
pairs (follow-up $q$, session end $\epsilon$ in the window of $q$) number at most $(n-1)E(t)$, with $E(t)$ the number of
sessions ended by $t$: for a given end, the follow-ups whose window holds it belong to distinct sessions that are in a
tool call at that instant, other than the one that ends (the count of the proof of Lemma~\ref{C:T3-LemS2}). So the third
term is at most $(n-1)\max_{k\in\mathcal K}\frac{\Delta_{k+1}}{\theta_k+1}\,E(t)$. For the fourth term,
Proposition~\ref{appS:prop-window}(a) at the stopping times $L=L^{\ell,a}$ (with $k_q$, hence $c_{k_q}$, read at $L$)
gives $E[\mathbf 1\{gN_q>c_{k_q}\}\mid\mathcal F_{L^{\ell,a}}]\le\pi_n(c_{k_q})$ for $q=q(\ell,a)$, and
Lemma~\ref{appS:lem-slots} with $(\mathcal F_t)$ gives that it is at most $\sum_{q\in\mathcal R(t),k_q\in\mathcal
K}\Delta_q\pi_n(c_{k_q})+o(|\mathcal R(t)|)$. The follow-ups of index $k+1$ sent by $t$ number at most
$N_0+B+\#\{j\le N(t):T_j\ge k+1\}$ ($B$ the number of burst sessions), which is $\lambda G_{k+1}t+o(t)$ almost surely by
the strong law for the marked Poisson process; $|\mathcal R(t)|=O(t)$ and $E(t)\le N_0+B+N(t)=\lambda t+o(t)$. Hence
almost surely $\sum_{q\in\mathrm{Miss}(t)}\Delta_q\le\lambda\,m^A_n(\theta)\,t+o(t)$.

\emph{(i).} The three steps of the proof of Theorem~\ref{C:T3S} apply with this bound in place of
Lemma~\ref{C:T3-LemS2}. Step~1 (the work bound~\eqref{appC1:workbound}): $\mu\,\mathrm{Busy}(t)$ is at most the service
in $[0,t]$, which is at most a constant plus $\sum_{j\le N(t)}(c^m_1+\sum_{k=2}^{T_j}c^h_k)+\sum_{q\in\mathrm{Miss}(t)}
\Delta_q=\lambda(W_h+m^A_n(\theta))t+o(t)$. Step~2: on $\Omega_Q$, $t-t_1-\mathrm{Idle}_{\rm cap}(t)\le\mathrm{Busy}(t)$.
Step~3 (Lemma~\ref{C:T3-LemS4}): $\limsup_t\mathrm{Idle}_{\rm cap}(t)/t\le\lambda D/(n\beta_n)$ almost surely. So almost
surely on $\Omega_Q$, $1\le\lambda\big((W_h+m^A_n(\theta))/\mu+D/(n\beta_n)\big)=\lambda/\lambda_A(n,\theta)$, which is
false when $\lambda<\lambda_A(n,\theta)$.

\emph{(ii).} With one threshold $t$ for all $k$ (a follow-up with $\rho_k(n)<\bar e_1t$ is counted as a miss, and
$\pi_n=1$ there), the misses among the first $m$ follow-ups number at most $C+\frac{n-1}{t+1}E_m+\sum_{q\in
R_m}\pi_n(\rho_{k_q}(n)-\bar e_1t)+o(m)$, with $E_m$ the number of sessions ended before the $m$-th send, by the same pair
count and Lemma~\ref{appS:lem-slots} with weights 1. Let $A$ be the number of fresh sessions that have passed the gate
before the $m$-th send; by the gate lemma they are the fresh labels $1,\dots,A$, at most $n$ of them have not ended,
and on $E_\infty$, $A\to\infty$ as $m\to\infty$. So $m\ge\sum_{j\le A}(T_j-1)-n(K-1)$, $E_m\le A+C$, and the follow-ups
of index $k+1$ in $R_m$ number at most $\#\{j\le A:T_j\ge k+1\}+C$. The strong law for the i.i.d.\ $T_j$ gives the
bound. If it is below 1, infinitely many sent follow-ups do not miss. On $E_\infty$ every sent follow-up is admitted:
admission is FCFS without skipping, so a request that is never admitted blocks every later admission, and then only the
finitely many sessions with a request admitted before it could end. So infinitely many follow-ups are admitted with a
hit, and no event $\mathcal T_{t_0}$ occurs on $E_\infty$.
\end{proof}

\subsubsection{Processor sharing: hits, no trap and return to empty}\label{appS:ps}

\begin{theorem}[Count cap under processor sharing]\label{appS:thm-ps}
Assume \ref{appS:H5}, \ref{appS:H6}, a cap $n\ge1$ and a pool $\poolM\ge\Emax$, keep or free mode. For
$\theta=(\theta_1,\dots,\theta_{K-1})\in\{0,\dots,n-1\}^{K-1}$ let
$w_K(\theta)=\max\{\Delta_{k+1}/(\theta_k+1):\theta_k<n-1\}$ and $u_K(\theta)=\max\{1/(\theta_k+1):\theta_k<n-1\}$ (both
$0$ if no $\theta_k$ is below $n-1$), and
\begin{gather*}
\bar m_n(\theta)=(n-1)\,G_K\,w_K(\theta)\\
\qquad+\sum_{k=1}^{K-1}G_{k+1}\Delta_{k+1}\,\tau_n\big(\rho_k(n)-\bar e_1\theta_k\big),\\
\varepsilon_n(\theta)=\frac1{E[T-1]}\Big((n-1)\,G_K\,u_K(\theta)\\
\qquad+\sum_{k=1}^{K-1}G_{k+1}\,\tau_n\big(\rho_k(n)-\bar e_1\theta_k\big)\Big),\\
\lambda_B(n)=\Big(W_h+\min_\theta\bar m_n(\theta)+\frac D{n\beta_n}\Big)^{-1}.
\end{gather*}
\begin{enumerate}[label=(\roman*),leftmargin=*,itemsep=1pt]
\item (Hits, at every arrival rate.) For every $\lambda>0$ and every $\theta$, almost surely the share of misses among
the first $m$ follow-ups sent has upper limit at most $\varepsilon_n(\theta)$. The same holds in $\Sigma_n(y)$.
\item (No trap, at every arrival rate.) If $\varepsilon_n(\theta)<1$ for some $\theta$, then $P(\mathcal T)=0$ for every
$\lambda>0$. This is so as soon as $\rho_1(n)\ge\bar e_1(n-1)$.
\item (Saturated throughput.) $X_-(n,\poolM)\ge\lambda_B(n)$, with $X_-$ of Lemma~\ref{appS:lem-sat}.
\item (Return to empty.) If $\lambda<\lambda_B(n)$, then almost surely the admission queue is empty at arbitrarily
large times, and there is a constant $C$ such that for every $(\mathcal F'_t)$-stopping time $t\ge t_*$ the time from
$t$ to the next instant at which no session is present has conditional mean at most $C(1+Q(t))$ given $\mathcal F'_t$
(Theorem~\ref{appS:thm-sat}(i)). This is the sense in which the paper says ``positive recurrent''; no Harris
recurrence, no stationary law and no tightness is claimed, and $C$ is not explicit.
\end{enumerate}
\end{theorem}
\begin{proof}
\emph{Every session ends.} Under (PS) a running request is served at rate at least $1/n$, and the head of the pool queue
is admitted at the latest when no request runs ($e\le\Emax\le\poolM$); so every request completes in finite time, every
tool call ends in finite time almost surely, and every session that has passed the gate ends in finite time. So
$\nu_g<\infty$ almost surely, in the open system every arriving session passes the gate and ends, and the follow-ups
whose window starts before $\nu_g$ are finitely many. In particular every sent follow-up is admitted.

\emph{The miss indicator.} For every follow-up $q=(i,k+1)$ put $\zeta_q=\mathbf 1\{\nu(L_q)\ge\nu_g\}\mathbf 1\{\bar
e_1\theta_k+\Phi(N_q,Y_q)>\rho_k(n)\}$, with $\nu(L_q)$ the index of the event $L_q$; the follow-ups with
$\nu(L_q)<\nu_g$ are finitely many and are counted as misses in the constant $C$ below. Let $\nu(L_q)\ge\nu_g$. If
$E^{\rm old}_q\le\theta_k$ and $\zeta_q=0$, then by~\eqref{appS:eq-cost} $\bar e_1|\mathrm{End}(L_q,S_q)|+gN^{\rm
ent}_q\le\bar e_1\theta_k+\Phi(N_q,Y_q)\le\rho_k(n)$ and $q$ hits (Lemma~\ref{appS:lem-room}; under \ref{appS:H5} its
size hypothesis holds for every session). So if $q$ misses, then $E^{\rm old}_q\ge\theta_k+1$ or $\zeta_q=1$; as
$E^{\rm old}_q\le n-1$, the first case needs $\theta_k<n-1$, and then $\mathbf 1\{E^{\rm old}_q\ge\theta_k+1\}\le
E^{\rm old}_q/(\theta_k+1)$. The pairs ($q$, completion of a turn $K$ in the window of $q$) number at most $n-1$ per
completion of a turn $K$, as in the proof of Theorem~\ref{appS:thm-any}. By Proposition~\ref{appS:prop-window}(b) at the
stopping indices $\hat\nu=\nu(L^{\ell,a})$ of Sec.~\ref{appS:slots} (with $k$, hence $\theta_k$ and $\rho_k(n)$, read in
$\mathfrak B_{\hat\nu}$), and since $\zeta_q=0$ on $\{\hat\nu<\nu_g\}\in\mathfrak B_{\hat\nu}$,
$E[\zeta_q\mid\mathfrak B_{\hat\nu}]\le\tau_n(\rho_k(n)-\bar e_1\theta_k)$ for every $q=q(\ell,a)$, which is the
hypothesis of Lemma~\ref{appS:lem-slots}.

\emph{(i).} Let $A$ be the number of random-count sessions that have passed the gate before the $m$-th send; they are the
first $A$ in arrival order (Lemma~\ref{C:G1-Lem12}(c)), with i.i.d.\ turn counts $T_1,\dots,T_A$, at most $n$ of them
have not ended, and $A\to\infty$. The misses among the first $m$ follow-ups number at most
\begin{multline*}
C+(n-1)\,u_K(\theta)\,\#\{j\le A:T_j=K\}\\
+\sum_{k}\tau_n\big(\rho_k(n)-\bar e_1\theta_k\big)\,\#\{j\le A:T_j\ge k+1\}+o(m)
\end{multline*}
by the pair count and Lemma~\ref{appS:lem-slots} with the blind history and weights 1, while
$m\ge\sum_{j\le A}(T_j-1)-n(K-1)$. The strong law for the $T_j$ gives (i) ($P(T=K)=G_K$). In $\Sigma_n(y)$ the same lines
hold with the supply $T'_j$.

\emph{(ii).} If the upper limit of the miss share is below 1, infinitely many follow-ups hit (every sent follow-up is
admitted) and no $\mathcal T_{t_0}$ occurs. With $\theta_k=n-1$ for all $k$, $\varepsilon_n(\theta)<1$ if and only if
$\tau_n(\rho_k(n)-\bar e_1(n-1))<1$ for some $k$ with $G_{k+1}>0$, that is $\rho_k(n)\ge\bar e_1(n-1)$; $k=1$ has
$G_2>0$.

\emph{(iii).} $X_-(n,\poolM)$ is the least of the $X_c$ over the closed classes $\mathcal C_c$ of
Lemma~\ref{appS:lem-sat}(b), and $X_c$ does not depend on the starting state $y$ (Lemma~\ref{appS:lem-sat}(c)). Fix a
class $\mathcal C_c$ and a discrete state $s\in\mathcal C_c$, and start $\Sigma_n(y)$ from a cap-idle state $y$ with
$\mathbf d(y)=s$ (its $n$ active sessions are in tool calls with exponential residuals; they are given-count sessions,
which $\nu_g$ handles). The chain of Lemma~\ref{appS:lem-sat}(b) starts in $\mathcal C_c$ and stays there, so almost
surely $A(t)/t=E_\Sigma(t)/t\to X_c$. Under (PS) the service in $[0,t]$ is $\mathrm{Busy}(t)$, and as in Step~1 of the
proof of Theorem~\ref{C:T3S} (the first line of~\ref{appS:T4}, before Lemma~\ref{C:T3-LemS2} is applied)
\begin{multline*}
\mathrm{Busy}(t)\le V^m_0+\sum_{j\le A(t)+n}\Big(c^m_1+\sum_{2\le k\le T'_j}c^h_k\Big)\\
+\sum_{q\in\mathrm{Miss}(t)}\Delta_q,
\end{multline*}
with $V^m_0\le n\Wmax$. By the miss indicator, the pair count and Lemma~\ref{appS:lem-slots} (weights $\Delta_q$), almost
surely
\begin{multline*}
\sum_{q\in\mathrm{Miss}(t)}\Delta_q\le C\\
+(n-1)\,w_K(\theta)\,\#\{j\le A(t)+n:T'_j=K\}\\
+\sum_k\Delta_{k+1}\tau_n\big(\rho_k(n)-\bar e_1\theta_k\big)\\
\times\#\{j\le A(t)+n:T'_j\ge k+1\}+o(t),
\end{multline*}
using that at most $nK+\sum_{j\le A(t)+n}(T'_j-1)=O(t)$ follow-ups are sent by $t$ ($A(t)\le2n+t/c_{\min}$). The strong
law for the i.i.d.\ $T'_j$ gives $\limsup_t\mathrm{Busy}(t)/t\le X_c\,(W_h+\bar m_n(\theta))$. By~\ref{appS:T3},
$\limsup_t\mathrm{Idle}_{\rm cap}(t)/t\le X_cD/(n\beta_n)$, and $t\le\mathrm{Busy}(t)+\mathrm{Idle}_{\rm cap}(t)$ in
$\Sigma_n$ (proof of Lemma~\ref{appS:lem-sat}(d)). Dividing by $t$: $1\le X_c\,(W_h+\bar m_n(\theta)+D/(n\beta_n))$ for
every $\theta$. As $c$ was arbitrary, this holds for every class, and $X_-\ge\lambda_B(n)$.

\emph{(iv).} (iii) and Theorem~\ref{appS:thm-sat}(i).
\end{proof}

\begin{lemma}[The mean number waiting outside is bounded]\label{appS:lem-queue}
Assume \ref{appS:H5} and $\lambda<X_-(n,\poolM)$. Under \ref{appS:H6}, $\lambda<\lambda_B(n)$ suffices by
Theorem~\ref{appS:thm-ps}(iii). Let $\Delta$ and
$q_0=n+1+\lceil\Delta/c_{\min}\rceil$ be the constants of the paragraph ``The drift'' of the proof of
Theorem~\ref{appS:thm-sat}, and put $c_0=n+\Delta/c_{\min}$,
$B_1=c_0^2+\lambda\Delta+(\lambda\Delta)^2+2q_0(1+\lambda\Delta)$. Then for every $(\mathcal F'_t)$-stopping time
$t\ge t_*$ and every integer $m\ge1$,
\[
\frac1{m\Delta}\,E\Big[\int_t^{t+m\Delta}Q(s)\,ds\ \Big|\ \mathcal F'_t\Big]\ \le\ \frac{B_1}2+\lambda\Delta+\frac{Q(t)^2}{2m}.
\]
So the time average of the mean number of sessions waiting outside is bounded, and so is the waiting time per arriving
session in this sense: the conditional mean, given $\mathcal F'_t$, of the waiting time accumulated in $(t,t+T]$,
divided by the mean number $\lambda T$ of arrivals, is at most $(B_1/2+\lambda\Delta)/\lambda+o(1)$ as $T\to\infty$
(real $T$).
\end{lemma}
\begin{proof}
From the drift paragraph, for every $(\mathcal F'_t)$-stopping time $s\ge t_*$: (D1) if $Q(s)\ge q_0$ then
$E[Q(s+\Delta)\mid\mathcal F'_s]\le Q(s)-1$; (D2) $E[Q(s+\Delta)\mid\mathcal F'_s]\le Q(s)+\lambda\Delta$; (D3) at most
$c_0$ requests complete in $(s,s+\Delta]$. After $t_B$ the queue grows only at Poisson epochs, and it loses a session
only at a final completion (Lemma~\ref{C:G1-Lem12}); so $\xi:=Q(s+\Delta)-Q(s)$ satisfies $-c_0\le\xi\le P$, where
$P=N(s+\Delta)-N(s)$ is, given $\mathcal F'_s$, a Poisson($\lambda\Delta$) variable (Lemma~\ref{appS:lem-rep}). Hence
$\xi^2\le c_0^2+P^2$ and $E[\xi^2\mid\mathcal F'_s]\le c_0^2+\lambda\Delta+(\lambda\Delta)^2$. With $Q_j=Q(t+j\Delta)$
and $\mathcal F'_j=\mathcal F'_{t+j\Delta}$, $E[Q_{j+1}^2\mid\mathcal F'_j]=Q_j^2+2Q_jE[\xi\mid\mathcal
F'_j]+E[\xi^2\mid\mathcal F'_j]$. If $Q_j\ge q_0$, (D1) gives at most $Q_j^2-2Q_j+c_0^2+\lambda\Delta+(\lambda\Delta)^2$;
if $Q_j<q_0$, (D2) gives at most $Q_j^2+2q_0\lambda\Delta+c_0^2+\lambda\Delta+(\lambda\Delta)^2\le Q_j^2-2Q_j+B_1$ (as
$2q_0-2Q_j\ge0$). So always $E[Q_{j+1}^2\mid\mathcal F'_j]\le Q_j^2-2Q_j+B_1$; all conditional means given $\mathcal F'_t$
are finite because $Q_j\le Q(t)+N(t+j\Delta)-N(t)$. Summing over $j<m$ and taking conditional means given $\mathcal F'_t$:
$2\sum_{j<m}E[Q_j\mid\mathcal F'_t]\le Q(t)^2+mB_1$. On $[t+j\Delta,t+(j+1)\Delta]$, $Q(s)\le
Q_j+N(t+(j+1)\Delta)-N(t+j\Delta)$, so $E[\int_{t+j\Delta}^{t+(j+1)\Delta}Q(s)\,ds\mid\mathcal F'_t]\le\Delta\,(E[Q_j\mid
\mathcal F'_t]+\lambda\Delta)$. Add over $j<m$. The integral of $Q$ over $(t,t+T]$ is the waiting time accumulated in that
interval. For real $T>\Delta$ let $m=\lceil T/\Delta\rceil$; as $Q\ge0$, the integral over $(t,t+T]$ is at most the one
over $(t,t+m\Delta]$, so its conditional mean divided by $\lambda T\ge\lambda(m-1)\Delta$ is at most
$\frac{m}{m-1}\big(\frac{B_1/2+\lambda\Delta}{\lambda}+\frac{Q(t)^2}{2\lambda m}\big)$, which is
$(B_1/2+\lambda\Delta)/\lambda+o(1)$ as $T\to\infty$ ($m\ge2$).
\end{proof}
\input{sections/lean/appGateBound}
\subsubsection{The rule, the calibrated pools, and what a cap cannot do}\label{appS:rule}

\paragraph{The rule.} Inputs: the pool $\poolM$; the size schedule ($\Emax$, $\bar e_1$, $g$, $\bar x_k$); the law of the
turn count ($G_k$, hence $K$ and $\bar h$); the mean tool time $\bar z$; the costs $c^m_k$, $c^h_k$ (in the calibrated
model they are fixed by the two measured rates \lref{} and $\mu_{\max}$ and the token counts). Let $\hat
n_\poolM=1+\lfloor(\poolM-\min_k\bar x_k)/\Emax\rfloor$, the largest cap for which some follow-up has room (in the
calibrated model $\min_k\bar x_k=\bar x_1$, and $\hat n_\poolM=\num{CSNHAT150}$, \num{CSNHAT300}, \num{CSNHAT600} and
\num{CSNHAT956} at the four pools). For $n=1,\dots,\hat n_\poolM$ compute $\beta_n$ (a finite recursion, $m^*\le n$),
$\tau_n$ at the arguments $\rho_k(n)-\bar e_1\theta$ (finite sums), and $\min_\theta\bar m_n(\theta)$: since $\tau_n$ is
nonincreasing, for a level $w$ of the pathwise term the best $\theta_k$ is the least $\theta$ with
$\Delta_{k+1}/(\theta+1)\le w$, or $n-1$ if that is not below $n-1$, and $w$ runs over the finite set
$\{0\}\cup\{\Delta_{k+1}/(t+1):k\le K-1,\ t\le n-2\}$; so the minimum over $\theta$ is found exactly. Put
\begin{gather*}
n^*(\poolM)=\arg\max_{1\le n\le\hat n_\poolM}\lambda_B(n),\\
r(n)=\frac{\lambda_B(n)}{\lmiss}=\frac{W_m}{W_h+\min_\theta\bar m_n(\theta)+D/(n\beta_n)}.
\end{gather*}
For $n>\hat n_\poolM$ no follow-up has room and $\lambda_B(n)=(W_m+D/(n\beta_n))^{-1}<\lmiss$; so when $r(n^*(\poolM))>1$,
$n^*(\poolM)$ maximizes $\lambda_B$ over all caps. The hit bound $1-\varepsilon_n$ and the no-trap statement read only
$\poolM$, the size schedule, the turn law and $n$; the rate reads also $\bar z$ and the costs, and the all-miss rate
enters as the unit $W_m=1/\lmiss$. The rule cannot be computed from \lmiss{} alone: the all-hit work $W_h$ and the miss
penalties $\Delta_k$ enter the rate.

\begin{corollary}[The calibrated pools]\label{appS:cor-cells}
In the calibrated model (keep mode; rates in units of \lref; certified rates and hit shares rounded down, ceilings up),
Table~\ref{appS:tab-cells} holds. So (a) the trap has probability zero at every arrival rate, (b) at every arrival rate
at least the stated share of the follow-ups hit, (c) at every arrival rate below $r(n^*)\lref$ the queue returns to empty
in the sense of Theorem~\ref{appS:thm-ps}(iv), with a bounded time-averaged mean number waiting outside
(Lemma~\ref{appS:lem-queue}), and (d) $r(n^*)>1$ at 300{,}000, 600{,}000 and 955{,}757 tokens. At 150{,}000 tokens (a)
to (c) hold with $r(n^*)<1$. For every unit-rate server of (W$_\mu$) with $\mu=1$, under (TM), the rates of the rows
``any server'' hold in the weak sense at the caps named there (not at $n^*$), with the hit shares of
Theorem~\ref{appS:thm-any}(ii) on $E_\infty$. The free-mode row is the proved free-mode rate at the largest cap whose full
contexts fit ($n_\poolM$; Corollary~\ref{CN:cor-free}), where no follow-up misses; in keep mode, the mode of the engines,
the rates $r(n^*)$ at 300{,}000, 600{,}000 and 955{,}757 tokens are below it by at most \num{CSGAP300}, \num{CSGAP600}
and \num{CSGAP956} percent. At the caps of Theorem~\ref{C:T3S}'s table and of the engine tests,
Table~\ref{appS:tab-caps} holds.
\end{corollary}

\begin{table}[ht]
\caption{The rule in the calibrated model (keep mode, exponential tool times; rates in units of \lref; model numbers,
not engine measurements).
PS: Theorem~\ref{appS:thm-ps}, unit-rate processor sharing, return to empty. Any server: Theorem~\ref{appS:thm-any},
every unit-rate server, weak sense, (TM). Certified rates and hit shares rounded down, ceilings up.}\label{appS:tab-cells}
\centering\footnotesize\setlength{\tabcolsep}{2.5pt}
\begin{tabular}{@{}lrrrr@{}}
\toprule
pool $\poolM$ & 150{,}000 & 300{,}000 & 600{,}000 & 955{,}757\\
\midrule
$n_\poolM$ & \num{CSNM150} & \num{CSNM300} & \num{CSNM600} & \num{CSNM956}\\
$n^*$ (the rule) & \num{CSNSTAR150} & \num{CSNSTAR300} & \num{CSNSTAR600} & \num{CSNSTAR956}\\
PS rate $r(n^*)$ & \num{CSRB150} & \num{CSRB300} & \num{CSRB600} & \num{CSRB956}\\
PS hits $\ge$ & \num{CSHITB150} & \num{CSHITB300} & \num{CSHITB600} & \num{CSHITB956}\\
any-server cap & \num{CSNA150} & \num{CSNA300} & \num{CSNA600} & \num{CSNA956}\\
any-server rate & \num{CSRA150} & \num{CSRA300} & \num{CSRA600} & \num{CSRA956}\\
any-server hits $\ge$ & \num{CSHITA150} & \num{CSHITA300} & \num{CSHITA600} & \num{CSHITA956}\\
Thm.~\ref{C:T3S} (cap) & \num{T3SA150} (\num{CSC8N150}) & \num{T3SA300} (\num{CSC8N300}) & \num{T3SA600} (\num{T3SAN600}) & \num{T3SA956} (\num{T3SAN956})\\
free, $\lambda_F(n_\poolM)$ & \num{CNLF150} & \num{CNLF300} & \num{CNLF600} & \num{CNLF956}\\
ceiling at $n^*$ & \num{CSCEIL150} & \num{CSCEIL300} & \num{CSCEIL600} & \num{CSCEIL956}\\
\bottomrule
\end{tabular}
\end{table}

\begin{table}[ht]
\caption{The certificates at the caps of Theorem~\ref{C:T3S}'s table (Table~\ref{appC1:tab}) and of the
engine tests (calibrated model, keep mode, exponential tool times of mean 5\,s; rates in units of \lref; model numbers). Ceiling: $\min(n/(D+W_h),1/W_h)$. Certified rates
rounded down, ceilings up.}\label{appS:tab-caps}
\centering\footnotesize\setlength{\tabcolsep}{3pt}
\begin{tabular}{@{}lrrrr@{}}
\toprule
cap, pool & Thm.~\ref{C:T3S} & any server & PS & ceiling\\
\midrule
\num{T3SAN956}, 955{,}757 & \num{T3SA956} & \num{CSRA12} & \num{CSRB12} & \num{CSCEIL12}\\
\num{T3SAN600}, 600{,}000 & \num{T3SA600} & \num{CSRA9} & \num{CSRB9} & \num{CSCEIL9}\\
\num{CSC8N300}, 300{,}000 & \num{T3SA300} & \num{CSRA300} & \num{CSRB300} & \num{CSCEIL300}\\
\num{CSC8N150}, 150{,}000 & \num{T3SA150} & \num{CSRA150} & \num{CSRB150} & \num{CSCEIL150}\\
\num{CAPSTD}, 300{,}000 & \num{CNNOFIT20} & \num{CNNOFIT20} & \num{CNNOFIT20} & \num{CNWHINV}\\
\bottomrule
\end{tabular}
\end{table}

\begin{proof}[Proof of Corollary~\ref{appS:cor-cells}]
Theorems~\ref{appS:thm-any} and~\ref{appS:thm-ps} and Lemma~\ref{appS:lem-queue}, evaluated by a script in double
precision (no interval arithmetic; the margins are far above rounding error) and recomputed by an independent script
from the definitions; every printed digit agrees. The free-mode row is $\lambda_F(n_\poolM)=(W_h+D/(n_\poolM\beta_{n_\poolM}))^{-1}$
of Corollary~\ref{CN:cor-free}, and the ceiling is Lemma~\ref{appS:lem-sat}(d). At the cap \num{CAPSTD} at 300{,}000
tokens every room is negative, and all three certificates give $1/(\lref(W_m+D/(n\beta_n)))$.
\end{proof}

\begin{proposition}[What no cap with room can do]\label{appS:prop-limits}
Assume \ref{appS:H5}. For every cap $n$ and every $\lambda>\min(n/(D+W_h),1/W_h)$, almost surely $Q(t)\to\infty$. In the
calibrated model:
\begin{enumerate}[label=(\alph*),leftmargin=*,itemsep=1pt]
\item at $\lambda=\lref$ every cap $n\le\num{CSNFAILREF}$, and at $\lambda=1.65\,\lref$ every cap $n\le\num{CSNFAIL165}$,
has $Q(t)\to\infty$ almost surely ($(D+W_h)\lref=\num{S5DH}$, $1.65\,(D+W_h)\lref=\num{CNS5D165VAL}$);
\item at 150{,}000 tokens every cap for which some follow-up has room ($n\le\num{CSNHAT150}$) has
$X_+(n,\poolM)\le\num{CSCEIL150}\,\lref$; for $n\ge5$ every room is negative ($4\Emax>\poolM-\bar x_1$; a
fortiori $5\Emax=\num{CSFIVEEMAX}>150{,}000$), Lemma~\ref{appS:lem-room} certifies no hit, and the rates of
Theorems~\ref{appS:thm-any} and~\ref{appS:thm-ps} at such $n$ are $(W_m+D/(n\beta_n))^{-1}<\lref$ (\num{CSNOROOM6}\,\lref{}
at $n=\num{CSNNEEDREF}$);
\item at 300{,}000 tokens every cap for which some follow-up has room ($n\le\num{CSNHAT300}$) has
$X_+(n,\poolM)\le\num{CSCEILHAT300}\,\lref<1.65\,\lref$; at the tested cap $n=\num{CAPSTD}$ every room is negative and the
rate of Theorems~\ref{C:T3S}, \ref{appS:thm-any} and~\ref{appS:thm-ps} is \num{CNNOFIT20}\,\lref.
\end{enumerate}
\end{proposition}
\begin{proof}
Lemma~\ref{appS:lem-sat}(d) gives $X_+(n,\poolM)\le\min(n/(D+W_h),1/W_h)$ and Theorem~\ref{appS:thm-sat}(ii) the growth
of the queue above $X_+$ (for every server with $\sigma\le1$, Proposition~\ref{appN:prop-ceiling} gives the same
ceiling $n/(D+W_h)$). The rest is arithmetic: $n/(D+W_h)$ in units of \lref{} is $n/\num{S5DH}$ up to rounding, and
$\rho_k(n)<0$ for all $k$ when $(n-1)\Emax>\poolM-\bar x_1$.
\end{proof}

\subsubsection{Mid-overload pausing-cap recovery and auto-release}\label{appS:rescue}

We now show that engaging a between-turn pausing gate mid-run from any overloaded state transfers
Theorem~\ref{appS:thm-ps}'s hit certificate and queue-drain guarantee, and auto-releases in finite expected time below
$\lambda_B(n)$. Fix a deterministic engagement time $t_{\mathrm{on}}\ge t_B$ (after all deterministic bursts) and a cap
$n\ge1$. Under rule ($\mathrm{G}_{\mathrm{pause}}$), the system runs uncapped \modelK{} on $[0,t_{\mathrm{on}}]$ (both
the FIFO arrival queue $\mathcal Q$ and the FIFO resume deque $\mathcal P$ are empty through all events at times
$\le t_{\mathrm{on}}$). From $t_{\mathrm{on}}$ onward, while the cap $n$ is engaged, a session is \emph{active}
($\mathrm{Act}$) while admitted and neither ended nor paused ($N_{\mathrm{act}}:=|\mathrm{Act}|$):
(1)~an arrival after $t_{\mathrm{on}}$ passes the gate immediately (entering $\mathrm{Act}$ and sending turn~1) if
$N_{\mathrm{act}}<n$ and $\mathcal P\cup\mathcal Q=\emptyset$, and joins the tail of $\mathcal Q$ otherwise;
(2)~at the end of a tool call after $t_{\mathrm{on}}$ of an active session $j$, if $N_{\mathrm{act}}>n$ then $j$ pauses
(leaving $\mathrm{Act}$ without sending its next turn and joining the tail of $\mathcal P$), whereas if
$N_{\mathrm{act}}\le n$ then $j$ remains in $\mathrm{Act}$ and sends its next turn immediately;
(3)~at a final completion after $t_{\mathrm{on}}$ of an active session $j$, $j$ leaves $\mathrm{Act}$; if the
pre-completion active count was $>n$ no replacement is promoted (attrition), whereas if it was $\le n$ and
$\mathcal P\cup\mathcal Q\ne\emptyset$ then the head of $\mathcal P$ (if $\mathcal P\ne\emptyset$, resuming by sending
its pending turn) or else the head of $\mathcal Q$ (sending turn~1) enters $\mathrm{Act}$ at once.
Under \emph{permanent engagement} ($\tau_{\mathrm{rel}}=\infty$) the cap stays engaged for all $t>t_{\mathrm{on}}$.
Under \emph{auto-release} with hold duration $\tau_{\mathrm{hold}}>0$, minimum engagement
$\tau_{\min}\ge\tau_{\mathrm{hold}}$, and check period $\Delta_{\mathrm{chk}}>0$ (matching the engine rescue gate), the
cap is removed at the first check tick $t_m=t_{\mathrm{on}}+m\Delta_{\mathrm{chk}}\ge t_{\mathrm{on}}+\tau_{\min}$
($m\in\mathbb Z_{\ge1}$) at which $|\mathcal P(u)|+|\mathcal Q(u)|=0$ for all $u\in[t_m-\tau_{\mathrm{hold}},t_m]$,
denoted $\tau_{\mathrm{rel}}$ ($\infty$ if none). Put $c^m_{\max}:=\max_{1\le k\le K}c^m_k$ and $H_m:=\sum_{j=1}^m 1/j$
($H_0:=0$).

\begin{proposition}[Mid-overload pausing-cap recovery and auto-release]\label{appS:prop-rescue}
Take the model and driving data of \ref{appS:H5} (under rule ($\mathrm{G}_{\mathrm{pause}}$) in place of (G)) and
\ref{appS:H6} with $\poolM\ge\Emax$, fix deterministic $t_{\mathrm{on}}\ge t_B$ and cap $n\ge1$, and read
$N_0:=|\mathrm{Act}(t_{\mathrm{on}})|$ and the engine outstanding request count $R_0\le N_0$ in $X(t_{\mathrm{on}})$
(after all events at times $\le t_{\mathrm{on}}$). Let $\tau_{\le n}:=\inf\{t\ge t_{\mathrm{on}}:N_{\mathrm{act}}(t)\le n\}$
and, under permanent engagement, $\tau_{\mathrm{resume}}:=\inf\{t\ge\tau_{\le n}:|\mathcal P(t)|=0\}$.
\begin{enumerate}[label=(\roman*),leftmargin=*,itemsep=1pt]
\item \emph{(Finite attrition and resume drain.)} At every $\lambda>0$, under permanent engagement, no session pauses
after $\tau_{\le n}$, $\mathcal P(t)=\emptyset$ for all $t\ge\tau_{\mathrm{resume}}$, and almost surely
$\tau_{\le n}\le\tau_{\mathrm{resume}}<\infty$, with
\begin{align*}
E[\tau_{\le n}-t_{\mathrm{on}}\mid\mathcal F_{t_{\mathrm{on}}}]
 &\le R_0\,c^m_{\max}+\bar z\,H_{N_0},\\
E[\tau_{\mathrm{resume}}-t_{\mathrm{on}}\mid\mathcal F_{t_{\mathrm{on}}}]
 &\le \mathbf 1\{N_0>n\}\,N_0\\
 &\quad\times\big(\Wmax+(K-1)\bar z\big).
\end{align*}
\item \emph{(Guaranteed hit floor and zero trap probability.)} At every $\lambda>0$, under permanent engagement, almost
surely the upper limit of the miss share among sent follow-ups is at most $\varepsilon_n(\theta)$ for every
$\theta\in\{0,\dots,n-1\}^{K-1}$, and if $\varepsilon_n(\theta)<1$ for some $\theta$ (in particular at $n^*(\poolM)$ at
each pool of Table~\ref{appS:tab-cells}), then $P(\mathcal T)=0$.
\item \emph{(Backlog drain and auto-release below $\lambda_B(n)$.)} If $\lambda<\lambda_B(n)$, then under auto-release
with any $\tau_{\min}\ge\tau_{\mathrm{hold}}>0$ and $\Delta_{\mathrm{chk}}>0$, almost surely $\tau_{\mathrm{rel}}<\infty$
and there exist finite constants $C_1,C_2$ depending only on the model parameters, $n$, $\lambda$, $\tau_{\min}$,
$\tau_{\mathrm{hold}}$, and $\Delta_{\mathrm{chk}}$ (not on $X(t_{\mathrm{on}})$) such that
$E[\tau_{\mathrm{rel}}-t_{\mathrm{on}}\mid\mathcal F_{t_{\mathrm{on}}}]\le C_1+C_2\,N_0$.
\end{enumerate}
\end{proposition}

\begin{proof}
\emph{Step 0 (Shift to $t_{\mathrm{on}}$).} On $[0,t_{\mathrm{on}}]$ the process is uncapped \modelK{}, all bursts have
arrived by $t_B\le t_{\mathrm{on}}$, and almost surely $X(t_{\mathrm{on}})$ is finite with finitely many follow-ups sent
in $[0,t_{\mathrm{on}}]$. On that full-probability event, conditionally on $\mathcal F_{t_{\mathrm{on}}}$,
$X(t_{\mathrm{on}})$ is a deterministic greedy-reduced initial state of \modelK{} (Definition~\ref{A:modelK}
item~\ref{A:modelK-init}: running requests owe $>0$ work and any waiting head fails the pool test) with $N_0$ active
sessions (whose turn counts, together with those of any ended sessions holding idle items in the pool, are fixed in
$\mathcal F_{t_{\mathrm{on}}}$), $R_0$ outstanding requests, and $\mathcal P(t_{\mathrm{on}})=\mathcal Q(t_{\mathrm{on}})=\emptyset$.
Applying Lemma~\ref{D:T1-LemR} at deterministic $t_{\mathrm{on}}$ to every finite prefix of the
$\mathcal F_{t_{\mathrm{on}}}$-measurable unended tool-call indices (the $N_0-R_0$ tool calls in progress at
$t_{\mathrm{on}}$, the unstarted tool calls of those $N_0$ active sessions, and the tool calls
$(N(t_{\mathrm{on}})+\ell,k)$ with $\ell\ge1$ and $1\le k\le K$, of post-$t_{\mathrm{on}}$ arrivals), together with
Lemma~\ref{A:ST-A0p}(i) for the shifted marked Poisson($\lambda$) stream $\Pi_{t_{\mathrm{on}}}$ on
$(t_{\mathrm{on}},\infty)$, shows that given $\mathcal F_{t_{\mathrm{on}}}$ all four families are jointly independent with
the exact laws of \ref{appS:H5} ($B=0$ bursts). Shifting time by $-t_{\mathrm{on}}$ (which leaves part~(ii)'s long-run
miss share invariant since $[0,t_{\mathrm{on}}]$ has finitely many follow-ups a.s.), it suffices to prove (i) to (iii) for
$t_{\mathrm{on}}=0$ from an arbitrary finite deterministic greedy-reduced initial state $X_0$ of \modelK{}
(item~\ref{A:modelK-init}) driven under ($\mathrm{G}_{\mathrm{pause}}$) by the data of \ref{appS:H5}, \ref{appS:H6} with
$B=0$, $N_0$ initial given-count active sessions, $R_0$ initial outstanding requests, and $\mathcal P_0=\mathcal Q_0=\emptyset$.

\emph{Step 1 (Local finiteness and blind history under permanent engagement).} Let $X^\infty$ be the permanently engaged
process ($\tau_{\mathrm{rel}}=\infty$). In the event-record convention of Sec.~\ref{appS:blind} (gate, pause/resume, send,
and pool-admission updates executed instantaneously inside each event $e_\nu$), each session contributes at most $1$
arrival, $K$ completions, and $K-1$ tool-call ends, so at most $2K$ events $e_\nu$ per session (at most $4K$ primitive
transitions including gate, pause/resume, and pool admissions; cf.\ Lemma~\ref{C:G1-Lem12}(e)); almost surely finitely
many events occur in bounded time. Order events $(e_\nu)_{\nu\ge1}$ at times $0\le t_1\le t_2\le\dots$ as in
Sec.~\ref{appS:blind} (simultaneous completions under (PS) taken one by one in the model's fixed tie-break order; $X_\nu$
is the event state after $e_\nu$). Because ($\mathrm{G}_{\mathrm{pause}}$) reads only $N_{\mathrm{act}}$, FIFO
$\mathcal P$ and $\mathcal Q$, and completion finality (while paused sessions in $\mathcal P$ hold neither an engine
request nor an active tool clock), the blind state after event $\nu$ is a deterministic function of $X_0$ and the first
$\nu$ blind records $\mathfrak B_\nu$. Hence the induction of Lemma~\ref{appS:lem-blind} holds verbatim for
$(\mathfrak B_\nu)$ in $X^\infty$, and therefore at every $(\mathfrak B_\nu)$-stopping index.

\emph{Step 2 (Proof of (i): attrition and resume drain).} Define the $(\mathfrak B_\nu)$-stopping indices
$\nu_{\le n}:=\min\{\nu\ge0:N_{\mathrm{act}}(X_\nu)\le n\}$ and
$\nu_{\mathrm{resume}}:=\min\{\nu\ge\nu_{\le n}:|\mathcal P(X_\nu)|=0\}$ ($t_0:=0$, $t_\infty:=\infty$).
By induction on $\nu\ge\nu_{\le n}$, ($\mathrm{G}_{\mathrm{pause}}$) keeps $N_{\mathrm{act}}(X_\nu)\le n$ (an arrival
enters $\mathrm{Act}$ only when $N_{\mathrm{act}}<n$, and a final completion promotes at most one session), so no
tool-call end after $\nu_{\le n}$ pauses a session and $|\mathcal P(X_\nu)|$ is non-increasing for $\nu\ge\nu_{\le n}$,
staying $0$ for all $\nu\ge\nu_{\mathrm{resume}}$. Because $X^\infty(t)$ is right-continuous (equal to the state after the
last event at timestamp $\le t$) and those two predicates persist across any further simultaneous events sharing timestamp
$t_{\nu_{\le n}}$ or $t_{\nu_{\mathrm{resume}}}$, we have $\tau_{\le n}=t_{\nu_{\le n}}$,
$\tau_{\mathrm{resume}}=t_{\nu_{\mathrm{resume}}}$, no session pauses after $\tau_{\le n}$, and
$\mathcal P(t)=\emptyset$ for all $t\ge\tau_{\mathrm{resume}}$.

If $N_0\le n$, then $\nu_{\le n}=\nu_{\mathrm{resume}}=0$ and $\tau_{\le n}=\tau_{\mathrm{resume}}=0$. Suppose $N_0>n$.
For every $0\le\nu<\nu_{\le n}$, $N_{\mathrm{act}}(X_\nu)>n$, so at event $\nu+1$ zero arrivals pass the gate, zero
sessions resume from $\mathcal P$, and every tool-call end pauses into $\mathcal P$; thus zero requests are sent at events
$1,\dots,\nu_{\le n}$. For each initial active session $j\in\{1,\dots,N_0\}$, let $Z^\circ_j$ be its initial tool-call
residual if $j$ is in a tool call in $X_0$, and otherwise its unused post-request tool-time variable $Z_{j,k_j}$ for its
initial outstanding request $(j,k_j)$ (Definition~\ref{A:modelK} item~\ref{A:modelK-tool}); these indices are
deterministic and pairwise distinct, so $Z^\circ_1,\dots,Z^\circ_{N_0}$ are i.i.d.\ $\mathrm{Exp}(\bar z)$. On
$\{\tau_{\le n}>R_0c^m_{\max}\}$, (PS) with greedy FCFS admission ($\poolM\ge\Emax$) works at total rate $1$ on initial
requests (total remaining work $\le R_0c^m_{\max}$) until all $R_0$ initial requests complete at events $<\nu_{\le n}$ by
time $R_0c^m_{\max}$, after which every initial session not already ended or paused is in its tool call $Z^\circ_j$ and
leaves $\mathrm{Act}$ by $R_0c^m_{\max}+Z^\circ_j$ if still before $\nu_{\le n}$. Since $N_{\mathrm{act}}$ reaches $n\ge1$
before all $N_0$ initial sessions can leave $\mathrm{Act}$,
$\tau_{\le n}\le R_0c^m_{\max}+\max_{1\le j\le N_0}Z^\circ_j$ holds everywhere, giving
$E[\tau_{\le n}]\le R_0c^m_{\max}+\bar z H_{N_0}$.

Moreover, when $N_0>n$, each event changes $N_{\mathrm{act}}$ by at most $1$, so $N_{\mathrm{act}}(X_{\nu_{\le n}})=n$; for
every $\nu_{\le n}\le\nu<\nu_{\mathrm{resume}}$, $|\mathcal P(X_\nu)|\ge1$, so every final completion promotes from
$\mathcal P$ (keeping $N_{\mathrm{act}}=n$, including at $\nu_{\mathrm{resume}}$) and no fresh arrival from $\mathcal Q$
is admitted at any event $\nu\le\nu_{\mathrm{resume}}$. Consequently, through event $\nu_{\mathrm{resume}}$ (hence on
$[0,\tau_{\mathrm{resume}})$), only the $N_0$ initial sessions ever run or enter tool calls, and
$N_{\mathrm{act}}(u)\ge n\ge1$ for all $u\in[0,\tau_{\mathrm{resume}})$. Every non-event instant
$u\in(0,\tau_{\mathrm{resume}})$ either has an outstanding request, where (PS) works at total rate $1$ on requests of the
$N_0$ initial sessions (total work $\le N_0\Wmax$), or has none, where all active sessions are in tool calls and $u$ lies
in one of the at most $K-1$ tool calls (initial residual included) of one of the $N_0$ initial sessions. Thus
$\tau_{\mathrm{resume}}\le N_0\Wmax+\sum_{j=1}^{N_0}Z^{\mathrm{tot}}_j$ pathwise with $E[Z^{\mathrm{tot}}_j]\le(K-1)\bar z$,
proving (i).

\emph{Step 3 (Exact reduction to $\mathfrak X_n$ at $\nu_{\mathrm{resume}}$ and proof of (ii)).} In both cases ($N_0\le n$,
where $\nu_{\mathrm{resume}}=0$, and $N_0>n$), zero fresh sessions have been admitted at events $\le\nu_{\mathrm{resume}}$,
$|\mathcal P(X_{\nu_{\mathrm{resume}}})|=0$, and $N_{\mathrm{act}}(X_{\nu_{\mathrm{resume}}})\le n$, with all active
sessions in $X_{\nu_{\mathrm{resume}}}$ belonging to the $N_0$ initial given-count sessions. Put
$Q_0:=|\mathcal Q(X_{\nu_{\mathrm{resume}}})|$. By Lemma~\ref{appS:lem-blind}(i),(iii) at the stopping index
$\nu_{\mathrm{resume}}$, almost surely no arrival or tool-call end occurs at timestamp $\tau_{\mathrm{resume}}$ after event
$\nu_{\mathrm{resume}}$; hence $Q_0=N(\tau_{\mathrm{resume}})$ a.s.\ (holding all fresh arrivals of
$(0,\tau_{\mathrm{resume}}]$ in FIFO order), and any remaining events at timestamp $\tau_{\mathrm{resume}}$ of index
$>\nu_{\mathrm{resume}}$ are completions of zero-remaining-work running requests in $X_{\nu_{\mathrm{resume}}}$ together
with the (G)-promotions and pool admissions they trigger (for all $\nu\ge\nu_{\mathrm{resume}}$,
$\mathcal P(X_\nu)=\emptyset$ so ($\mathrm{G}_{\mathrm{pause}}$) coincides with static rule (G) of $\mathfrak X_n$). By
Lemma~\ref{appS:lem-blind} at $\nu_{\mathrm{resume}}$, conditionally on $\mathfrak B_{\nu_{\mathrm{resume}}}$, the
in-progress tool-call residuals in $X_{\nu_{\mathrm{resume}}}$, all unused future tool times, the shifted post-$\tau_{\mathrm{resume}}$
Poisson($\lambda$) arrival process, and the i.i.d.\ turn counts (of law $T$, $\kappa=0$) of all $Q_0$ queued and future
fresh sessions are jointly independent with the laws of \ref{appS:H5}. Thus, conditionally on
$\mathfrak B_{\nu_{\mathrm{resume}}}$, $\tilde X(u):=X^\infty(\tau_{\mathrm{resume}}+u)$ ($u\ge0$) is the right-continuous
process of a member of $\mathfrak X_n$ under \ref{appS:H5}, \ref{appS:H6} started at $u=0$ from initial event state
$\tilde X_0:=X_{\nu_{\mathrm{resume}}}$ ($B=0$ bursts, $t_*=0$ since every active session in $\tilde X_0$ is given-count,
zero-remaining-work initial running requests permitted by Definition~\ref{A:modelK} item~\ref{A:modelK-init}, and initial
gate queue $|\mathcal Q(\tilde X_0)|=Q_0$ random-count sessions as in Lemma~\ref{appS:lem-rep}). Since at most $N_0(K-1)$
follow-ups were sent at events $\le\nu_{\mathrm{resume}}$, applying Theorem~\ref{appS:thm-ps}(i),(ii) conditionally on
$\mathfrak B_{\nu_{\mathrm{resume}}}$ gives (ii).

\emph{Step 4 (Proof of (iii): auto-release).} Assume $\lambda<\lambda_B(n)$ ($\le X_-(n,\poolM)$ by
Theorem~\ref{appS:thm-ps}(iii)) and couple the auto-releasing process $X^{\mathrm{rel}}$ with $X^\infty$ on the same
driving data; they agree on $[0,\tau_{\mathrm{rel}}]$. Work in $\tilde X(u)=X^\infty(\tau_{\mathrm{resume}}+u)$
conditionally on $\mathfrak B_{\nu_{\mathrm{resume}}}$, write $\tilde Q(u):=|\mathcal Q(\tilde X(u))|$ for $\tilde X$'s
gate queue length, let $(\tilde{\mathcal F}'_u)_{u\ge0}$ be Lemma~\ref{appS:lem-rep}'s filtration for $\tilde X$, and let
$C$ be Theorem~\ref{appS:thm-sat}(i)'s constant (depending only on the model parameters, $n$, and $\lambda$, independent
of $\tilde X_0$). Put $u_0:=(\tau_{\min}-\tau_{\mathrm{resume}})_+$ ($\mathfrak B_{\nu_{\mathrm{resume}}}$-measurable) and
$w:=\tau_{\mathrm{hold}}+\Delta_{\mathrm{chk}}$. Define $(\tilde{\mathcal F}'_u)$-stopping times inductively:
$\tilde\sigma_1:=\inf\{u\ge u_0:\tilde X(u)\text{ has no session present}\}$; for $k\ge1$, let $E_k$ be the event that zero
arrivals of $\tilde X$ occur in $(\tilde\sigma_k,\tilde\sigma_k+w]$, put $\tilde s_k:=\tilde\sigma_k+w$, and define
$\tilde\sigma_{k+1}:=\inf\{u\ge\tilde s_k:\tilde X(u)\text{ has no session present}\}$. On $E_k$, $\tilde X$ is completely
empty throughout $[\tilde\sigma_k,\tilde\sigma_k+w]$, so $X^\infty$ has $|\mathcal P|+|\mathcal Q|=0$ on
$[\tau_{\mathrm{resume}}+\tilde\sigma_k,\tau_{\mathrm{resume}}+\tilde\sigma_k+w]$. Because
$\tau_{\mathrm{resume}}+\tilde\sigma_k\ge\tau_{\min}$ and
$[\tau_{\mathrm{resume}}+\tilde\sigma_k+\tau_{\mathrm{hold}},\tau_{\mathrm{resume}}+\tilde\sigma_k+w]$ has length
$\Delta_{\mathrm{chk}}$, it contains at least one check tick $t_m\ge\tau_{\min}+\tau_{\mathrm{hold}}>\tau_{\min}$ whose
preceding $\tau_{\mathrm{hold}}$-window lies inside $[\tau_{\mathrm{resume}}+\tilde\sigma_k,\tau_{\mathrm{resume}}+\tilde\sigma_k+w]$;
hence $\tau_{\mathrm{rel}}\le\tau_{\mathrm{resume}}+\tilde\sigma_k+w$ on $E_k$.

Let $F_k:=\bigcap_{j=1}^{k-1}E_j^c$ ($F_1:=\Omega$), so $F_k\in\tilde{\mathcal F}'_{\tilde s_{k-1}}\subseteq
\tilde{\mathcal F}'_{\tilde\sigma_k}$ ($k\ge2$). By Theorem~\ref{appS:thm-sat}(i) ($t_*=0$) at $u_0$,
$\tilde\sigma_1<\infty$ a.s.\ and
$E[\tilde\sigma_1-u_0\mid\mathfrak B_{\nu_{\mathrm{resume}}}]\le C(1+E[\tilde Q(u_0)\mid\mathfrak B_{\nu_{\mathrm{resume}}}])$,
where $\tilde Q(u_0)\le Q_0+(\text{arrivals in }(\tau_{\mathrm{resume}},\tau_{\mathrm{resume}}+u_0])$, so
$E[\tilde Q(u_0)\mid\mathfrak B_{\nu_{\mathrm{resume}}}]\le Q_0+\lambda\tau_{\min}$. By Lemma~\ref{appS:lem-rep}(iii) at
$\tilde\sigma_k$, $P(E_k\mid\tilde{\mathcal F}'_{\tilde\sigma_k})=e^{-\lambda w}=:\alpha\in(0,1)$ a.s.\ on
$\{\tilde\sigma_k<\infty\}$, so inductively $\tilde\sigma_k<\infty$ a.s.\ and
$P(F_k\mid\mathfrak B_{\nu_{\mathrm{resume}}})=(1-\alpha)^{k-1}$. Since $\tilde X$ is empty at $\tilde\sigma_k$,
$\tilde Q(\tilde s_k)$ is at most the arrivals in $(\tilde\sigma_k,\tilde\sigma_k+w]$ (conditional mean $\lambda w$ given
$\tilde{\mathcal F}'_{\tilde\sigma_k}$); using $\mathbf 1_{F_{k+1}}\le\mathbf 1_{F_k}$ and Theorem~\ref{appS:thm-sat}(i)
at $\tilde s_k$,
\begin{align*}
&E\big[(\tilde\sigma_{k+1}-\tilde s_k)\mathbf 1_{F_{k+1}}\mid\mathfrak B_{\nu_{\mathrm{resume}}}\big]\\
 &\quad\le C\,E\big[(1+\tilde Q(\tilde s_k))\mathbf 1_{F_{k+1}}\mid\mathfrak B_{\nu_{\mathrm{resume}}}\big]\\
 &\quad\le C\big((1-\alpha)^k+\lambda w(1-\alpha)^{k-1}\big).
\end{align*}
Then $\tau_{\mathrm{rel}}\le\tau_{\mathrm{resume}}+u_0+(\tilde\sigma_1-u_0)+\sum_{k\ge1}w\mathbf 1_{F_k}+
\sum_{k\ge1}(\tilde\sigma_{k+1}-\tilde s_k)\mathbf 1_{F_{k+1}}$ a.s., so
\begin{align*}
&E[\tau_{\mathrm{rel}}\mid\mathfrak B_{\nu_{\mathrm{resume}}}]\\
 &\quad\le \tau_{\mathrm{resume}}+\tau_{\min}+C(1+Q_0+\lambda\tau_{\min})\\
 &\qquad+\frac{w+C(1-\alpha+\lambda w)}{\alpha}.
\end{align*}
In the natural right-continuous filtration $(\mathcal F^{X^\infty}_t)_{t\ge0}$ of $X^\infty$, $\tau_{\mathrm{resume}}$ is
a stopping time and $N(t)-\lambda t$ is a martingale (non-anticipation of future arrivals), so optional sampling at
$\tau_{\mathrm{resume}}\wedge m$ and monotone convergence yield
$E[Q_0]=E[N(\tau_{\mathrm{resume}})]=\lambda E[\tau_{\mathrm{resume}}]$. Taking total expectations and applying (i)'s
bound on $E[\tau_{\mathrm{resume}}]$ gives $E[\tau_{\mathrm{rel}}]\le C_1+C_2N_0$.
\end{proof}

\begin{remark}[Scope after auto-release]\label{appS:rem-rescue}
Proposition~\ref{appS:prop-rescue} proves recovery and auto-release for one engagement of ($\mathrm{G}_{\mathrm{pause}}$)
at a cap $n$ satisfying $\lambda<\lambda_B(n)$ (such as $n^*(\poolM)$ below $r(n^*)\lref$). At $\tau_{\mathrm{rel}}$ the
system returns to uncapped \modelK{} from a low-occupancy state ($N_{\mathrm{act}}(\tau_{\mathrm{rel}})\le n$,
$\mathcal P=\mathcal Q=\emptyset$); over an infinite horizon at $\lambda>\lmiss$ ($\mustar=1$ in \ref{appS:H5}), uncapped
\modelK{} eventually re-enters the trap almost surely (Theorem~\ref{thm:threshold-full}(ii)), so repeated bursts or
infinite horizons require re-engaging ($\mathrm{G}_{\mathrm{pause}}$) on demand. Zero-trap and above-\lref{} auto-release
guarantees do not cover caps above $\hat n_\poolM$ (such as cap \num{CAPSTD} at 300{,}000 tokens, where
$\varepsilon_{\num{CAPSTD}}\ge1$ and $\lambda_B(\num{CAPSTD})=\num{CNNOFIT20}\,\lref<\lref$), and token-budget
parking/headroom gates remain outside Proposition~\ref{appS:prop-rescue}.
\end{remark}

\subsection{The miss certificate holds for every lossless remedy}\label{appN:cert}

\begin{lemma}[Miss certificate in $\mathfrak L$]\label{appN:lem-cert}
Assume \ref{appN:L1} to~\ref{appN:L3}. On every path, every follow-up sent at an event of the path whose send is bad
misses. Equivalently, a follow-up sent at an event of the path that hits had a good send.
\end{lemma}

\begin{proof}
Let $r=(i,k+1)$, sent at an event $S\ge0$, hit. Two cases for $i$'s item. Either turn $k$ of $i$ completed at an event
$L\le S$ of the path, and its item $s_i$ was inserted at $L$ (turn $k$ is not final, so this happens in both modes);
or $i$ was in a tool call in the initial state and its item is an initial idle item, which by (IS) has a recency
before time~0; put $L=0$ in that case. In both cases, every item inserted at an event after the insertion of $s_i$
(in the second case: at any event of the path) is more recent than $s_i$. Let $A$ be the admission of $r$. Since $r$
hits, $i$'s item is resident in the event state just before $A$. It is idle on the event interval $(L,A)$, because $i$
has no outstanding request between $L$ and its send, and $r$ waits from its send to $A$.

Take $q\in\mathrm{Out}(S^-)$, a request of a session $j\ne i$. In free mode take $q\in\mathrm{Out}_{\rm nf}(S^-)$. Then
$q$ was sent before $r$, or it is a waiting or running request of the initial state, which precedes every later send by
(IS); so $q\prec r$. Admission is FCFS without skipping, so $r$ is admitted only as the head, and every request $\prec r$
is admitted before $A$. Hence $q$ is admitted before $A$. Just before $A$ one of two cases holds.
\begin{itemize}[leftmargin=*,itemsep=0pt]
\item $q$ still runs. It then holds its reservation $e_q\ge x_q$ by (H2).
\item $q$ completed at an event $u$ before $A$. Since $q$ is outstanding in $S^-$, $u$ comes after the send of $r$,
hence after the insertion of $s_i$. In keep mode, and in free mode because $q$ is non-final, $q$'s item is inserted at
$u$, so it is more recent than $i$'s item. It is not evicted before $A$. Under LRU an eviction removes idle items in
increasing recency, so evicting $q$'s item at some admission before $A$ would first evict $i$'s older idle item, which
is resident just before $A$. It is not removed by $j$'s next admission either. $j$ sends its next request only after
$u$, hence after $r$'s send, so that request is $\succ r$ and is admitted after $A$.
\end{itemize}
So just before $A$, the pool holds for every such $q$ either the reservation $e_q$ or the item $x_q$, an object of size
at least $x_q$. These objects belong to distinct sessions $j\ne i$, one per session: each session has at most one
outstanding request (\ref{appN:L3}), at most one idle item, and no idle item while a request of it runs (its own item is
removed at its admission, item~\ref{A:modelK-item} of Definition~\ref{A:modelK}). So they are distinct objects of the
pool, and distinct from $i$'s item. (Inv) holds in that event state, so $\sum_qx_q+s_i\le\poolM$. The contrapositive is
the claim.
\end{proof}

\begin{remark}[In words]\label{appN:rem-cert}
A follow-up can hit only if, at its send, the cache items of the requests of other sessions outstanding in the engine
(keep mode; in free mode, of the non-final ones), counting each request's item $x_q$ and not its reservation, leave room
in the pool for its own. Lemma~\ref{appN:lem-cert} extends the miss certificate of Lemma~\ref{A:ST-A2b}, the case of
\modelK, to arbitrary send delays, with the sizes $x_q$ in place of a lower bound; its proof repeats the argument of
Lemma~\ref{A:ST-A1}(b). It uses only the engine rules \ref{appN:L2}, the order of the sends and one outstanding request
per session. It never uses how the send times arise, so it holds for every gate and every parking rule. It does not hold
if eviction is changed (pins), or if requests are admitted out of send order.
\end{remark}

\subsection{What forces the trap, and what does not}\label{appN:trap}

\begin{theorem}[Outstanding mass above the pool traps every lossless remedy]\label{appN:thm-trap}
Assume \ref{appN:L1} to~\ref{appN:L5}. Let $t_0\ge0$ be a random variable with values in $[0,\infty)$ (a deterministic
time is allowed). Let $\mathcal E_{t_0}$ be the set of paths on which every follow-up sent at a time $>t_0$ has a bad
send. It is an event: it is the countable intersection over request labels $(j,k)$, $k\ge2$, of the events
$\{(j,k)\text{ not sent}\}\cup\{S_{j,k}\le t_0\}\cup\{(j,k)\text{ sent with a bad send}\}$, each measurable by
\ref{appN:L5}. A sufficient condition is that, at every such send, $|\mathrm{Out}(S^-)|\ge L_M+1$ (free mode:
$|\mathrm{Out}_{\rm nf}(S^-)|\ge L_M+1$). Another sufficient condition is that the outstanding context mass there
exceeds $\poolM-x_{\min}$. Then:
\begin{enumerate}[label=(\alph*),leftmargin=*,itemsep=1pt]
\item on $\mathcal E_{t_0}$ the path is trapped from $t_0$, that is $\mathcal E_{t_0}\subseteq\mathcal T_{t_0}$;
\item if $\lambda>\lmiss$, then almost surely on $\mathcal E_{t_0}$
\[
\liminf_{t\to\infty}\frac{Q(t)}{t}\ \ge\ \frac{\lambda W_m-1}{\Wmax}\ >\ 0 .
\]
So (St) fails on $\mathcal E_{t_0}$ up to a null set: $P(\Omega_{\rm St}\cap\mathcal E_{t_0})=0$.
\end{enumerate}
\end{theorem}

\begin{proof}
\emph{The two sufficient conditions.} If $|\mathrm{Out}(S^-)|\ge L_M+1$, then
$\sum_{\mathrm{Out}}x_q\ge(L_M+1)x_{\min}>\poolM-x_{\min}\ge\poolM-s_i$, since $L_M+1>(\poolM-x_{\min})/x_{\min}$ and
$s_i\ge x_{\min}$ by (H2). If the outstanding mass exceeds $\poolM-x_{\min}$, the same last step applies.

(a) Each follow-up sent after $t_0$ misses by Lemma~\ref{appN:lem-cert}. This includes a follow-up that is never
admitted, which is not a hit by definition.

(b) Let $J(t)$ be the set of fresh sessions that arrive in $(t_0,t]$ and have ended by $t$. A session that arrives
after $t_0$ sends all its follow-ups after $t_0$, since $S_{j,k}\ge$ its arrival. On $\mathcal E_{t_0}$ all of them
miss, so its work is $W^m_j$. A completed request has received exactly its work (\ref{appN:L4}), and the total service
in $[0,t]$ is at most $t$. Hence $\sum_{j\in J(t)}W^m_j\le t$. Fresh sessions that arrived in $(t_0,t]$ and are not in
$J(t)$ are counted in $Q(t)$, and $W^m_j\le\Wmax$. So
\[
\sum_{j=N(t_0)+1}^{N(t)}W^m_j\ \le\ t+\Wmax\,Q(t).
\]
The $W^m_j$ are i.i.d.\ with mean $W_m$ (they depend on $T_j$ only), and $N(t)/t\to\lambda$ almost surely. By the
strong law, the left side divided by $t$ tends to $\lambda W_m$ almost surely; the finitely many terms with
$j\le N(t_0)$ do not matter, because $N(t_0)<\infty$. Dividing by $t$ gives the bound on the event, up to a null set.
Since $\lambda W_m>1$, $Q(t)\to\infty$ linearly, so $Q(t_i)/t_i\to0$ fails along every sequence.
\end{proof}

Theorem~\ref{appN:thm-trap}(a) is pathwise. It needs no hypothesis on the server or the tool times, and it holds for
every gate and parking rule. Part (b) needs only $\sigma\le1$ and $\lambda>\lmiss$. For a follow-up to hit, the outstanding mass at its send
must satisfy \eqref{appN:eq-good}. This leaves the mass at other sends unrestricted by that condition. Proposition~\ref{A:UI-St2} proves that, without
control and under its hypotheses, the path is trapped ($\mathcal T$ occurs) almost surely above $\muinf\lmiss$. Whether
the stronger event $\bigcup_m\mathcal E_m$ of bad sends also has probability one there is not claimed: the proof of
Proposition~\ref{A:UI-St2} goes through a sub-event of $\mathcal T$, and we have not checked that it lies in
$\bigcup_m\mathcal E_m$.

\subsection{What every lossless remedy that keeps up must do}\label{appN:work}

\begin{theorem}[Keeping up above the all-miss rate needs good sends]\label{appN:thm-work}
Assume \ref{appN:L1} to~\ref{appN:L5} and (St) at the rate $\lambda$. For $t\ge0$ let $E(t)$ be the set of fresh sessions
$j\le N(t)$ that have ended by $t$, $\mathrm{Hit}(t)$ the set of follow-ups of sessions in $E(t)$ that hit, and
$\mathrm{Good}(t)$ the set of follow-ups $(j,k)$ of fresh sessions $j\le N(t)$ that are sent by $t$ with a good send.
Then $\mathrm{Hit}(t)\subseteq\mathrm{Good}(t)$ for every $t$, and almost surely on $\Omega_{\rm St}$, along the times
$t_i$ of (St),
\begin{multline}\label{appN:eq-work}
\liminf_{i\to\infty}\ \frac1{N(t_i)}\sum_{(j,k)\in\mathrm{Good}(t_i)}\Delta_k\\
\ge\ \liminf_{i\to\infty}\ \frac1{N(t_i)}\sum_{(j,k)\in\mathrm{Hit}(t_i)}\Delta_k\ \ge\ W_m-\frac1\lambda .
\end{multline}
\end{theorem}

\begin{proof}
Fix $t$. There are $N(t)-Q(t)$ sessions in $E(t)$. An ended session received exactly its work
$W_j=W^m_j-\sum_{(j,k)\ \rm hit}\Delta_k$, because a hit at turn $k$ costs $c^h_k=c^m_k-\Delta_k$ and a miss costs
$c^m_k$. The service in $[0,t]$ is at most $t$, so
\[
\sum_{j\in E(t)}\Big(W^m_j-\sum_{(j,k)\ \rm hit}\Delta_k\Big)\le t.
\]
Every follow-up of a fresh session in $E(t)$ was sent at an event of the path (fresh sessions arrive after time~0) and by
$t$, and by Lemma~\ref{appN:lem-cert} every hit had a good send. So $\mathrm{Hit}(t)\subseteq\mathrm{Good}(t)$, and
$\Delta_k\ge0$. Hence
\begin{multline*}
\sum_{(j,k)\in\mathrm{Good}(t)}\Delta_k\ \ge\ \sum_{(j,k)\in\mathrm{Hit}(t)}\Delta_k\ \ge\ \sum_{j\in E(t)}W^m_j-t\\
\ge\ \sum_{j\le N(t)}W^m_j-\Wmax\,Q(t)-t .
\end{multline*}
Divide by $N(t_i)$, which is finite and positive for large $i$ almost surely. Almost surely, $N(t_i)\to\infty$, the
strong law gives $N(t_i)^{-1}\sum_{j\le N(t_i)}W^m_j\to W_m$, and $t_i/N(t_i)\to1/\lambda$. On $\Omega_{\rm St}$,
$Q(t_i)/N(t_i)=(Q(t_i)/t_i)(t_i/N(t_i))\to0$. This gives \eqref{appN:eq-work}.
\end{proof}

\begin{corollary}[The forms used in the paper]\label{appN:cor-forms}
Under the hypotheses of Theorem~\ref{appN:thm-work}, and for (a), (b) also $W_h<W_m$ (which gives $\Delta_{\max}>0$,
since $W_m-W_h=\sum_{k\ge2}G_k\Delta_k$), almost surely on $\Omega_{\rm St}$ (the sums in (a), (b) may also be taken over
$\mathrm{Hit}(t_i)$):
\begin{enumerate}[label=(\alph*),leftmargin=*,itemsep=1pt]
\item \emph{(Saved share.)} With $\mathrm{Pot}(t)=\sum_{j\le N(t)}P_j$, the work that hits could save for all fresh
sessions,
\[\liminf_i\ \mathrm{Pot}(t_i)^{-1}\textstyle\sum_{\mathrm{Good}(t_i)}\Delta_k\ \ge\ h^*(\lambda)\quad\text{of
\eqref{appN:eq-hstar}.}\]
\item \emph{(Good sends per session.)}
\[\liminf_i|\mathrm{Good}(t_i)|/N(t_i)\ \ge\ (W_m-1/\lambda)/\Delta_{\max}.\]
\item \emph{(A count bound at those sends.)} At every good send, at most $L_M$ requests of other sessions are
outstanding (free mode: non-final ones), and their context mass is at most $\poolM-x_{\min}$.
\item \emph{(The all-hit ceiling.)} $\lambda\le1/W_h$.
\item \emph{(With Theorem~\ref{appN:thm-trap}.)} For $\lambda>\lmiss$ and every finite $t_0$,
$P(\Omega_{\rm St}\cap\mathcal E_{t_0})=0$.
\end{enumerate}
\end{corollary}

\begin{proof}
(a) By the strong law $\mathrm{Pot}(t_i)/N(t_i)\to W_m-W_h>0$; divide \eqref{appN:eq-work} by it. (b)
$\sum_{\mathrm{Good}}\Delta_k\le\Delta_{\max}|\mathrm{Good}|$ and $\Delta_{\max}>0$. (c) This is \eqref{appN:eq-good}
with $x_q\ge x_{\min}$ and $s_i\ge x_{\min}$: $|\mathrm{Out}|x_{\min}\le\poolM-x_{\min}$ gives $|\mathrm{Out}|\le L_M$.
(d) $\sum_{\mathrm{Good}(t)}\Delta_k\le\mathrm{Pot}(t)$, since every good follow-up is a follow-up of some $j\le N(t)$,
at most one per turn index. So $W_m-1/\lambda\le\liminf_i\mathrm{Pot}(t_i)/N(t_i)=W_m-W_h$ by \eqref{appN:eq-work} and
the strong law (this needs no assumption $W_h<W_m$). (e) This is Theorem~\ref{appN:thm-trap}(b) with deterministic
$t_0$.
\end{proof}

\paragraph{Reading.} Suppose $W_h<W_m$ and $\lambda>\lmiss$. On the event in (St), along its sequence of times, the fraction of potential work savings realized by hits has lower limit at least $h^*(\lambda)$ almost surely. At $1.65\,\lref$ in the calibrated model this is at least \num{CNHSTAR165}. The number of good sends per fresh arrival has lower limit at least \num{CNGOOD165}. These are aggregate bounds. Each hit requires a good send, but the work balance imposes no cap on the outstanding mass at all sends.

A cap $n$ suffices for a good send of turn $k+1$ if $(n-1)\Emax+\bar x_k\le\poolM$. At most $n-1$ other sessions are active (Lemma~\ref{C:G1-Lem12}(a)), each with at most one outstanding request of size at most $\Emax$. For the calibrated sizes, $k=59$ is the most demanding case. This test gives $n\le\num{CNEVERYGOOD300}$, \num{CNEVERYGOOD600} and \num{CNEVERYGOOD956} at 300{,}000, 600{,}000 and 955{,}757 tokens, respectively. At 300{,}000 tokens, $1.65\,\lref$ and $\bar z=5$\,s, the cap ceiling (Proposition~\ref{appN:prop-ceiling}) requires $n\ge\num{CNS5D165}$ to keep up. No cap meets both inequalities. The sufficient test leaves open whether every send is good at the empirical cap of \num{CAPSTD}.

\paragraph{A lossless control with unbounded peaks.}\phantomsection\label{appN:peaks}
We construct a control in Definition~\ref{appN:def-L} that empties repeatedly above \lmiss{} even though the outstanding mass at follow-up sends is almost surely unbounded. Use the calibrated 300{,}000-token model in keep mode with greedy FCFS admission, unit-rate processor sharing, no external bursts and an empty start. Take $\lambda=1.1\,\lref<\num{CSRB300}\,\lref\le\lambda_B(7)$ (Corollary~\ref{appS:cor-cells}).

\emph{Policy.} Collect arrivals for one second. At its end send their first turns together in arrival order. Until this batch finishes, hold all later arrivals outside in FIFO order. Then apply the seven-slot gate to them and new arrivals until no session remains, and repeat. Empty drain stages take zero time. The controller observes final completions and never delays follow-ups. These rules with fixed tie breaking are measurable and obey \ref{appN:L1} to~\ref{appN:L5}. Bounded intervals contain finitely many arrivals and cycle starts, and each session has at most $K$ turns. Items left by departed sessions are never reused. They precede all new inserts in eviction order and do not affect the admission test on running reservations. Thus removing those old items in a coupled copy leaves all subsequent hits and service times unchanged.

\emph{Finite mean cycle.} In a cycle let $J$ be the Poisson count in the one-second window and $H$ the time from release until the batch finishes. Until it drains, either the server works or a batch member is in a tool call, apart from instantaneous events. Thus $H$ is at most $J\Wmax$ plus the batch's total tool time, with finite mean. The batch evolves independently of arrivals after release, so the number $m$ waiting at the switch is conditionally Poisson with mean $\lambda H$ given $H$.

The switch is a stopping time for the arrival process marked by turn counts and tool times. Restart the clock there and condition only on $m$ and the waiting sessions' turn counts. Their tool times are unused and independent of this conditioning. Future marked arrivals are independent by the strong Markov property. The gate therefore starts with a given initial queue. Let $t_*$ be the first time all $m$ have passed the gate, zero if $m=0$. Under this conditioning Theorem~\ref{appS:thm-sat} gives
\[
 E t_* \le (7+m)(\Wmax+K\bar z).
\]
By FIFO, later arrivals cannot affect $t_*$. Only they can still be queued outside at $t_*$, so the mean number there is at most $\lambda E t_*$. Apply Theorem~\ref{appS:thm-ps}(iv) at $t_*$ in the gate filtration, which hides fresh turn counts until gate admission. Averaging its bound gives mean gate duration at most $C+(1+C\lambda)E t_*$, with $C$ independent of the initial queue. Since $E m=\lambda E H<\infty$ before conditioning, the cycle has finite mean.

\emph{Peaks at follow-up sends.} Cycle ends are also stopping times for the marked Poisson process. Each cycle thus has fresh independent input. Cycles last at least one second and end with no sessions present, so (St) holds almost surely.

Put $r=\lfloor 300{,}000/2100\rfloor=142$ and $c=c^m_1$. Fix an integer $a\ge1$. With positive probability $J\ge r+a$, the first session has at least two turns and its first tool wait is less than $c$. Its first request starts immediately and receives rate at least $1/r$ since every reservation is at least 2100 tokens. It completes within $rc$ of release, so the follow-up is sent less than $(r+1)c$ after release. At unit total speed at most $r$ first turns can have completed by then. At least $a$ other first turns remain outstanding, of mass at least $2100a$. For each $a$ this occurs infinitely often almost surely by independence, hence simultaneously for all $a$ by countability. Thus neither the active count nor outstanding mass has a uniform bound. For $a>L_M$ these sends are bad, consistent with Corollary~\ref{appN:cor-forms}(c). Running reservations always fit the pool.

\subsection{What a cap must be told}\label{appN:told}

\begin{proposition}[No cap computed from the pool, the all-miss rate, the costs and the turn law is stable for every
workload]\label{appN:prop-blind}
Fix a pool $\poolM>0$, costs $0<c^h_k\le c^m_k$ by turn index with $c^h_1=c^m_1$ and $W_h<W_m$, and a turn law $T\le K$
with $G_2>0$. These fix $\lmiss=1/W_m$ and $W_h$. Let $F$ be any map from such inputs $(\poolM,c,\mathcal L(T))$ to caps,
and put $n_0=F(\poolM,c,\mathcal L(T))$. A fixed cap that reads nothing is the case of a constant $F$.
\begin{enumerate}[label=(\alph*),leftmargin=*,itemsep=1pt]
\item Let $\bar z>\bar z(n_0):=(n_0/\lmiss-W_h)/E[T-1]$. In the gated model with cap $n_0$, in either mode, with any
pool, any sizes, any server with $\sigma\le1$, and i.i.d.\ tool times of any law with mean $\bar z$ (Poisson arrivals,
(P5), finite initial state, finitely many bursts), the admission queue grows linearly almost surely at every
$\lambda\ge\lmiss$.
\item For every $\bar z\in(0,\infty)$ there are sizes, with the given pool $\poolM$, and a cap $n'$ such that, with
exponential tool times of mean $\bar z$ and a server of (W$_\mu$) with $\mu=1$ satisfying (I) and the gate rule (G),
Theorem~\ref{C:T3S} gives stability in the weak sense of cap $n'$ at every
\[
\lambda<\lambda_1:=\big(W_m-\tfrac13(W_m-W_h)\big)^{-1},
\]
and $\lambda_1>\lmiss$.
Under (PS) it is positive recurrent there (Corollary~\ref{CN:cor-T2}).
\end{enumerate}
So for every rule $F$ there is a workload, with the same pool, costs and turn law and hence the same $\lmiss$, in which
$F$'s cap is unstable at every rate $\ge\lmiss$ while another cap is stable on $(\lmiss,\lambda_1)$ (take
$\bar z>\bar z(n_0)$ and the sizes of (b); (a) holds for any sizes). The workload of (b) has small sizes with the costs
held fixed. Since (a) holds for any sizes, no map $F$ of $(\poolM,c,\mathcal L(T))$ and the sizes gives a count cap that
is stable above $\lmiss$ for every $\bar z$ (for fixed sizes, take $\bar z>\bar z(n_0)$ in (a)): such a cap must depend
on $\bar z$ (through $D$). This is all that is proved; it does not say which further information suffices.
\end{proposition}

\begin{proof}
(a) $\bar z>\bar z(n_0)$ is $D+W_h>n_0W_m$, that is $n_0/(D+W_h)<\lmiss\le\lambda$. Proposition~\ref{appN:prop-ceiling}
(its hypotheses are the ones listed) gives $\liminf_tQ(t)/t\ge\lambda-n_0/(D+W_h)>0$ almost surely. $\lmiss$ does not
depend on $\bar z$ or on the sizes.

(b) Put $\eta=(W_m-W_h)/3>0$, $D=E[T-1]\bar z$, $n'=\max(1,\lceil D/\eta\rceil)$,
$g=\lceil\Delta_{\max}(n'-1)/\eta\rceil$, and constant sizes $e_k=x_k=s:=\poolM/(n'+g)$ for all $k$. Then (H1) and (H2)
hold, $\Emax=s\le\poolM$, and ($\bar X$) holds with $\bar x_k=s$. In the notation of Theorem~\ref{C:T3S}
(\eqref{appC1:gamma}, \eqref{appC1:Wprime}): $\gamma_k=\lfloor(\poolM-s)/s\rfloor-(n'-1)=(n'+g-1)-(n'-1)=g\ge0$ for every
$k$. So $f_k=\Delta_{k+1}/(g+1)\le\Delta_{\max}/(g+1)=:w$, and $K_w=\{k:f_k>w\}=\emptyset$. Hence
$W'_{n'}(w)=W_h+w(n'-1)$. If $n'=1$ this is $W_h$. Otherwise $g+1>\Delta_{\max}(n'-1)/\eta$ gives $w(n'-1)<\eta$. Since
$m^*\ge1$, $\beta_{n'}\ge1$ and $D/(n'\beta_{n'})\le D/n'\le\eta$. So, at $\mu=1$,
\[
\begin{split}
\lambda_S(n',w)&=\Big(W'_{n'}(w)+\frac D{n'\beta_{n'}}\Big)^{-1}\ \ge\ \frac1{W_h+2\eta}\\
&=\frac1{W_m-\eta}=\lambda_1>\frac1{W_m}=\lmiss .
\end{split}
\]
Theorem~\ref{C:T3S} holds under its hypotheses ((H1), (H2), $K<\infty$, $\poolM\ge\Emax$, ($\bar X$), (W$_\mu$), (I),
(G), Poisson arrivals, i.i.d.\ $T$, exponential tool times, (P5), finite initial state, finitely many bursts, the model's
hit rule). All of these hold here, so the queue is empty at arbitrarily large times almost surely for every
$\lambda<\lambda_S(n',w)$, in particular for $\lambda<\lambda_1$. Corollary~\ref{CN:cor-T2} gives positive recurrence
under (PS).
\end{proof}

In the calibrated costs, $\lambda_1=\num{CNLAMBDA1}\,\lref$. The construction of (b) decouples the sizes from the costs,
which the model allows; in an engine, costs grow with tokens.

\begin{example}[The calibrated model]\label{appN:ex-cal}
Use the calibrated model of App.~\ref{appC1:proxy} ($E[T-1]$, $W_h$, $W_m$ as printed there).
\begin{enumerate}[label=(\roman*),leftmargin=*,itemsep=1pt]
\item The cap \num{T3SAN956}, which App.~\ref{appS:sec} certifies at 955{,}757 tokens when $\bar z=5$\,s up to
\num{CSRB12}\,\lref{} under processor sharing and up to \num{CSRA12}\,\lref{} for every unit-rate server in the weak sense
(Table~\ref{appS:tab-caps}; Theorem~\ref{C:T3S} alone gives \num{T3SA956}\,\lref), is unstable at every rate $\ge\lref$, at
every pool and for every tool law, in any workload whose mean tool time exceeds \num{CNZBAR12}\,s
(Proposition~\ref{appN:prop-blind}(a)). This does not contradict those theorems, which are for $\bar z=5$\,s. The thresholds are \num{CNZBAR9}\,s for the cap \num{T3SAN600} (600{,}000 tokens), \num{CNZBAR20}\,s
for the cap 20 and \num{CNZBAR64}\,s for the cap 64.
\item With the calibrated sizes at 955{,}757 tokens and $\bar z\in\{12,14,16,20,30\}$\,s, Theorem~\ref{C:T3S} gives no
cap $n\ge1$ a rate above \lref. Proof: a cap certifies at least one hit iff $n\le\lfloor(\poolM-\bar x_1)/\Emax\rfloor+1$
(App.~\ref{appC1:t3s}); for these caps the best rate, maximized over $w\ge0$, is \num{CNBEST956Z12}\,\lref{} at
$\bar z=12$\,s, with $n=\num{CNBEST956Z12N}$ (over $n\le60$).%
\ The maximum over $w\ge0$ is attained in $\{0\}\cup\{f_k\}$: $\lambda_S(n,w)$ depends on $w$ only through $W'_n(w)$,
which between consecutive values of the $f_k$ is linear and increasing in $w$ ($K_w$ is constant there) and drops at
each $f_k$, where $k$ leaves $K_w$; so its infimum over $w\ge0$ is attained at $w=0$ or at some $f_k$. For a cap that
certifies no hit every $\gamma_k<0$, so $f_k=+\infty$ and $K_w=\{1,\dots,K-1\}$ for every $w\ge0$,
$W'_n(w)\ge W_h+\sum_{k\ge2}G_k\Delta_k=W_m$, and $\lambda_S(n,w)<1/W_m=\lref$ (these rates tend to \lref{} from below:
\num{CNN200Z12}\,\lref{} at $n=200$). So in the calibrated sizes the example shows only that the old cap fails; it does
not show that another cap succeeds there.
\item With sizes scaled by $1/4$ (equivalently, a pool of four times 955{,}757 tokens with the calibrated sizes) and
$\bar z=\num{CNQZBAR}$\,s ($1.5$ times the threshold of the cap \num{T3SAN956}), the cap \num{T3SAN956} fails at every
rate $\ge\lref$, while Theorem~\ref{C:T3S} covers the cap \num{CNQCAP} up to \num{CNQRATE}\,\lref.
\item At $1.65\,\lref$ and $\bar z=5$\,s, every cap $n<\num{CNS5D165}$ is unstable at every pool, since
$1.65\,(D+W_h)\lref=\num{CNS5D165VAL}$ (Proposition~\ref{appN:prop-ceiling}). This includes the cap
\num{CSNSTAR300} that the rule of App.~\ref{appS:sec} chooses at 300{,}000 tokens, whose best certificate is
\num{CSRB300}\,\lref{} under processor sharing (\num{CSRA300}\,\lref{} for every unit-rate server; Theorem~\ref{C:T3S}
alone gives \num{T3SA300}\,\lref): certified above \lref, and still unstable at $1.65\,\lref$.
\end{enumerate}
\end{example}

\begin{conjecture}[Open-loop release]\label{appN:conj-release}
A control in $\mathfrak L$ whose sends read only the arrival epochs and its own randomness (no completion, no session
end, no gauge) is trapped almost surely above $\muinf\lmiss$, as \modelK{} is (Proposition~\ref{A:UI-St2}). Not proved:
the proof of Proposition~\ref{A:UI-St2} uses Poisson sends of turn~1, and a released stream is not Poisson in general.
\end{conjecture}

\subsection{What is not proved}\label{appN:np}\label{appS:np}

\begin{enumerate}[label=G\arabic*.,leftmargin=*,itemsep=1pt]
\item \emph{Uniqueness} of the cap among lossless remedies does not hold in the test (PARK, HEADROOM and the AIMD windows
also prevented the trap, at \num{BS135RATE} and $\num{BSTRATE}\,\lref$). Switched on at \num{RESC2TON} inside the trap at
$\num{RESC2RATE}\,\lref$, parking also brought the hits back (recovered at \num{RESC2PARKK} seed values) and headroom
admission brought them back in part but did not meet the recovery rule (\num{RESC2HEADROOMOWNGOOD} recovered,
the remaining seven intermediate between trapped and recovered); App.~\ref{app:rescue2} gives the scope, the rules
and the limits not tested. No theorem printed here says the cap is better than any other rule on any
measure; in particular, which of the cap and shedding at $n$ finishes more sessions is not stated. No theorem says that a lossless remedy must contain a cap or any bound on the sessions under way:
Theorem~\ref{appN:thm-work} is a necessary condition met also by the uncontrolled engine in its hit state.
\item \emph{The bad-send event without control.} That $\bigcup_m\mathcal E_m$ has probability one in \modelK{} above
$\muinf\lmiss$ (stronger than the trap of Proposition~\ref{A:UI-St2}) is not proved.
\item \emph{PARK in $\mathfrak L$ and its good sends.} Whether PARK's parking precedes the send, and whether its token
budget keeps the sends good, are modelling readings, not proved. \emph{Sufficiency for PARK, HEADROOM, AIMD.} No
stability theorem, and Theorem~\ref{GB:thm} gives none of them the cap's miss bound: HEADROOM bounds no count, and PARK and the AIMD windows pause admitted sessions and are not record gates. They
are in $\mathfrak L$ only as model readings (an observation).
\item \emph{Unbounded peaks.} The example in App.~\ref{appN:peaks} concerns (St) and permits arbitrarily large transient delays. It leaves open what stronger delay guarantees require.
\item \emph{Conjecture~\ref{appN:conj-release}} (open-loop release is trapped) is not proved.
\item \emph{Impossibility for every blind rule.} Proposition~\ref{appN:prop-blind} covers count caps, whatever they are
computed from. A rule that reads nothing but scales with the pool (for example a token budget) is not covered.
\item \emph{Calibrated sizes.} With the calibrated sizes at 955{,}757 tokens, the half ``another cap succeeds'' of
Proposition~\ref{appN:prop-blind} is not shown for $\bar z\ge12$\,s (Example~\ref{appN:ex-cal}(ii); item S10 below). The construction
shrinks the sizes with the costs held fixed, which is a model freedom. In an engine, costs scale with tokens.
\item \emph{Engine statements.} Everything is in the model with $\sigma\le1$ and the unit convention $\lmiss=\lref$, an
identification that was not tested. The identification of the model's
$X_\pm(n,\poolM)$ with the engine's measured closed-loop curve is not proved.
\item \emph{A pool-time bound for every remedy} (with exponential tools, a hit needs its item resident through its tool
call; this would bound the stable rate by about $\lref(1+b\poolM/\bar z)$, $b$ the prefill cost per token). It was
sketched, not proved, and it is not binding at 300{,}000 tokens.
\end{enumerate}

\emph{About the rule of App.~\ref{appS:sec} and its certificate.}

\begin{enumerate}[label=S\arabic*.,leftmargin=*,itemsep=1pt]
\item \emph{A cap stable at \lref{} at 150{,}000 tokens.} No cap is certified above \lref{} there by this certificate; the best certified
rate is \num{CSRB150}\,\lref{} ($n=\num{CSNSTAR150}$). A cap stable at \lref{} needs $n\ge\num{CSNNEEDREF}$
(Proposition~\ref{appS:prop-limits}(a)), and then $(n-1)\Emax>\poolM$: a proof must use the actual sizes of the other
sessions under way at the start of the tool call, that is, a bound on the joint law of their turn indices at the
completion epochs of the saturated system. These are coupled through the server, and no product bound over slots is
proved.
\item \emph{The tested cell: cap \num{CAPSTD} at 300{,}000 tokens at $1.65\,\lref$.} Outside the certificate for the same
reason ($n>\hat n_\poolM=\num{CSNHAT300}$; certified \num{CNNOFIT20}\,\lref). It passes the necessary conditions: a rate of
$1.65\,\lref$ needs $n\ge\num{CNS5D165}$, and its ceiling is \num{CNWHINV}\,\lref. Caps above $\hat n_\poolM$ get no
certificate from this method.
\item \emph{The mean wait.} Lemma~\ref{appS:lem-queue} bounds a time average of means. No stationary law, no almost sure
limit of the average wait and no tightness is proved, and the constants are not usable at engine scale.
\item \emph{Between $\lambda_B(n)$ and $X_+(n,\poolM)$} nothing is proved; $X_-$ and $X_+$ are not separated.
\item \emph{Tool times that are not exponential, or with different means.} Proposition~\ref{appS:prop-window} uses the
lack of memory and the symmetry of the race; no statement is made otherwise.
\item \emph{Servers.} Theorem~\ref{appS:thm-ps} is for processor sharing (the blind history needs a server whose next
event is a function of the blind state and which reads no turn count). Theorem~\ref{appS:thm-any} covers every server
of (W$_\mu$) in the weak sense only, and only under (TM); with random size vectors that are not a function of the turn
count it is not proved. Parts (i) and (ii) of Theorem~\ref{appS:thm-ps} hold, with the same constant and on the event
that infinitely many follow-ups are sent, for every count-bounded record gate (Theorem~\ref{GB:thm}); for such gates
Theorem~\ref{appS:thm-any} is not proved (App.~\ref{GB:sec}, ``Not claimed'').
\item \emph{The remedy claim} (App.~\ref{appN:np}, G1). Outside App.~\ref{GB:sec}, App.~\ref{appS:sec} proves
rates for count caps only; there Theorem~\ref{GB:thm} carries parts (i) and (ii) of Theorem~\ref{appS:thm-ps} to every
count-bounded record gate, whether the excess waits or is refused, on the same event.
\item \emph{A gate that is not told when a session ends} (a time-out gate) is not covered.
\item \emph{Sizes that are not bounded by a line} $\bar e_1+g(\kappa-1)$: \ref{appS:H2} is needed; with $\bar e_1=\Emax$
the certificate is that of Theorem~\ref{C:T3S}.
\item \emph{Mean tool times other than 5\,s.} The numbers are for $\bar z=5$\,s; at $\bar z\ge12$\,s this certificate
was not evaluated (Theorem~\ref{C:T3S} certifies no cap above \lref{} there, Example~\ref{appN:ex-cal}(ii)).
\item \emph{Tightness.} The bounds are not tight: a discrete-event simulation of the calibrated model found no miss at the caps $n\le n_\poolM$; not a proof. The slack is in the full context charged to each session under way and in the count of all follow-ups of
the others where only those of entrants matter.
\item \emph{Engines.} Nothing here is an engine statement: the engine's sizes, turn law, tool times and server are not
those of the calibrated model.
\end{enumerate}

\subsection{Numbers}\label{appN:numbers}

Every value below is a value of the calibrated model with a unit-rate server (App.~\ref{appC1:proxy}), computed by a
script from the definitions and recomputed independently; none is an engine measurement. Lower bounds are rounded down
and thresholds of instability up.
\begin{center}\footnotesize
\setlength{\tabcolsep}{3pt}
\begin{tabular}{@{}p{0.52\linewidth}p{0.42\linewidth}@{}}
\toprule
quantity & value \\
\midrule
$W_h/W_m$ & \num{CNWHWM} \\
$h^*$ for $\lambda/\lref$ from 1.15 to 2.5 & \num{CNHSTAR} \\
$h^*$ at $1.65\,\lref$ & \num{CNHSTAR165} \\
good sends per session at $1.65\,\lref$ (Cor.~\ref{appN:cor-forms}(b)) & $\ge$ \num{CNGOOD165} \\
$L_M$ at 300{,}000 tokens & \num{CNLM300} \\
$\bar z(n)$ of Prop.~\ref{appN:prop-blind}(a), caps 9, 12, 20, 64 (s) & \num{CNZBAR9}, \num{CNZBAR12}, \num{CNZBAR20}, \num{CNZBAR64} \\
caps unstable at every pool at $1.65\,\lref$, $\bar z=5$\,s & $n<\num{CNS5D165}$ \\
sufficient count test for good sends ($k=59$) & $n\le\num{CNEVERYGOOD300}$, \num{CNEVERYGOOD600}, \num{CNEVERYGOOD956} \\
$\lambda_1$ of Prop.~\ref{appN:prop-blind}(b), calibrated costs & \num{CNLAMBDA1}\,\lref \\
\bottomrule
\end{tabular}
\end{center}

%% file: sections/lean/appGateBound.tex
\providecommand{\supp}[1]{\ref*{S-#1}}
\providecommand{\psref}[1]{\ifcsname r@#1\endcsname\ref{#1}\else\ref{#1}\fi}

\subsubsection{The bound, not the queue: other admission rules}\label{GB:sec}

Theorem~\ref{appS:thm-ps} is stated for the cap (at most $n$ under way, the others wait in arrival order, none is
refused). Its parts (i) and (ii) rest on the bound and not on the queue: for every count-bounded record gate
(Definition~\ref{GB:def}), whether the excess waits (in any order, for any time) or is refused, we prove parts (i) and
(ii) on the event that infinitely many follow-ups are sent (a rule that stops admitting is trapped trivially); and
we state what the model gives for shedding at $n$ (proofs in App.~\ref{GB:S-sec}).
Every statement is about the model of Theorem~\ref{appS:thm-ps} (unit-rate processor
sharing with first-come first-served pool admission, exponential tool times of one mean, sizes and costs by turn index
with $e_k\le\bar e_1+g(k-1)$, $\bar h<1$, $G_2>0$, keep or free mode, $\poolM\ge\Emax$), none about an engine.

\paragraph{Record gates.} We keep the data of \ref{appS:H5}, \ref{appS:H6} and replace rule (G) and the admission
queue of Definition~\ref{C:G1-Def11} by a gate.
\begin{definition}[Record gates; the classes $\mathfrak Y$ and $\mathfrak Y_n$]\label{GB:def}
A process with a record gate is built from these data by the following rules.
\begin{enumerate}[label=(RG\arabic*),ref=(RG\arabic*),leftmargin=*,itemsep=1pt]
\item\label{GB:RG1} \emph{Phases.} A session is \emph{waiting} from its arrival until the gate admits or refuses it,
and \emph{active} (under way) from its admission (time~$0$ for an initially active one) until its final turn
completes. A refused session leaves for good, sends nothing and holds no item; a waiting session has no request and no
item. The initial state has finitely many active and finitely many waiting sessions.
\item\label{GB:RG2} \emph{Nothing after admission.} At its admission a session sends turn~1; turn $k+1$ is sent at the
end $L_{j,k}+Z_{j,k}$ of the tool call. The gate never pauses, parks or removes an active session and does nothing to
the pool. The pool and the server of the model (items~\ref{A:modelK-item} to~\ref{A:modelK-lru} of
Definition~\ref{A:modelK}, and (PS)) are unchanged and see only the requests that are sent.
\item\label{GB:RG3} \emph{Events and records.} An \emph{event} is an arrival, the end of a tool call, the completion
of a request, or a \emph{gate action}: the admission or the refusal of one waiting session, an event of its own as in
Definition~\ref{C:G1-Def11}(d) (in App.~\ref{appS:blind} a gate admission is produced at the same instant as the event
that causes it, so the indices $\nu$ and the $\sigma$-fields $\mathfrak B_\nu$ here differ from those of App.~\ref{appS:blind}). The pool
admissions with their hit decisions and evictions are produced at the same
instant as in App.~\ref{appS:blind}. The \emph{blind record} of an event is that of App.~\ref{appS:blind} (time, kind,
session and, for a completion, the turn index and whether it is final) and, for a gate action, whether it admits or
refuses. The gate's own randomness is a random element $U_G$; $U_G$ and the five families of (P5) are jointly
independent. $\mathfrak B_\nu$ is generated by $U_G$ and the first $\nu$ blind records ($\mathfrak B_0=\sigma(U_G)$).
\item\label{GB:RG4} \emph{The gate reads the records only.} After event $\nu$ the gate fixes a \emph{candidate}: a delay
$c^G_\nu\in[0,\infty]$ ($\infty$ when nobody waits) and, if it is finite, the admission or the refusal of a session
waiting after event $\nu$. The candidate is a measurable function of $U_G$ and of the first $\nu$ blind records,
defined on every history. The next event is the earliest of the gate's candidate, the server's candidate (the next
completion under (PS)), the next burst, the next Poisson epoch and the ends of the tool calls in progress; objects at
equal times are taken in the fixed order of Definition~\ref{C:G1-Def11}(e), in which a gate candidate comes first.
\end{enumerate}
$\mathfrak Y$ is the class of the processes so built; we call their gates \emph{record gates}. For $n\ge1$,
$\mathfrak Y_n\subseteq\mathfrak Y$ is the class of those whose initial state has at most $n$ active sessions and whose
gate never fixes an admission after an event state with $n$ active sessions; in them at most $n$ sessions are active
at every event state. We call their gates \emph{count-bounded record gates}.
\end{definition}

\emph{Local finiteness.} Almost surely finitely many sessions arrive in bounded time, and each session has at most
$2K+1$ events (its arrival, one gate action, at most $K$ completions and $K-1$ ends of tool calls); so, as in
Lemma~\ref{C:G1-Lem12}(e), almost surely finitely many events occur in bounded time. All statements below are on such
paths.

So a record gate reads its own randomness, the clock and the blind records, and through them the whole state of the
model without the turn counts (Lemma~\ref{GB:lem-path}(a)). It reads neither the turn count of any session that has
not ended (waiting, under way or still to arrive; it sees only that the completed turns were not final), nor the
remaining length of any tool call that has not ended, nor a future arrival. ``Record'' refers to the blind records of
App.~\ref{appS:blind}, not to the records of the tests; we do not say ``blind'', because the ``blind rule''
(App.~\ref{appN:np}, on Proposition~\ref{appN:prop-blind}) is a cap fixed in advance from the pool, the all-miss rate,
the costs and the turn law. Being adapted to the filtration of Definition~\ref{A:modelK} is not enough: that filtration
reveals a turn count at the arrival, so a gate adapted to it may select by turn counts; such a gate is not a record
gate.

\emph{Members of $\mathfrak Y_n$.} (1) The cap, rule (G): $\mathfrak X_n$ under (CN). (2) \emph{Shedding at $n$},
$\mathrm{SHED}_n$: an arriving session is admitted with delay $0$ if fewer than $n$ sessions are active and refused
with delay $0$ otherwise; it starts with at most $n$ active and nobody waiting. (3) Any order of service, any delay
before an admission, any time-out after which a waiting session is refused, any randomized mixture of waiting and
refusing, any bound $n(\cdot)\le n$ read from the records.
\emph{Not record gates:} rules that pause or park a session between turns (see \ref{GB:RG2}), rules that change eviction, gates
that read turn counts.

\paragraph{Windows; regular follow-ups.} For a follow-up $q=(i,k+1)$ whose previous turn completes at an event $L_q$
of the path, $S_q$ is its send, $k_q=k$, and its \emph{window} is the set of event states from the one just after $L_q$
to the one just before $S_q$, in the order in which the model processes events. $\mathrm{Act}$, $\mathrm{Adm}$,
$\mathrm{End}$, $J_q$, $D^+_q$, $N_q$, $N^{\rm ent}_q$, $Y_q$, $E^{\rm old}_q$, $E^{\rm new}_q$ and $\Phi$ are those of
Apps.~\ref{appS:setting}, \ref{appS:room}, with ``passes the gate'' read as ``is admitted by the gate''. Fix $n\ge1$.
Such a $q$ is \emph{$n$-startable} if at most $n$ sessions are active just after $L_q$, and \emph{$n$-regular} if at
every event state of its window at most $n$ sessions are active and every active session is a random-count session;
every other follow-up is \emph{not $n$-regular} (among them every follow-up of a given-count session and every
follow-up in a tool call, waiting or running at time~$0$). $\mathcal T$ is the trapped event of
Theorem~\ref{appS:thm-ps}; $\Omega_{\rm fu}$ is the event that infinitely many follow-ups are sent; $R_m$ is the set of
the first $m$ follow-ups in the order of their sends, $\mathrm{Miss}_m\subseteq R_m$ those admitted with a miss,
$\mathrm{NR}_m\subseteq R_m$ those that are not $n$-regular, and $E^K_m$ the number of completions of a turn $K$ before
the $m$-th send.

\begin{lemma}[Pathwise facts under a record gate]\label{GB:lem-path}
\begin{enumerate}[label=(\alph*),ref=(\alph*),leftmargin=*,itemsep=1pt]
\item\label{GB:path-a} In $\mathfrak Y$ the \emph{blind state} after event $\nu$ (the waiting sessions with their
arrival times; the active sessions with their turn index and whether their request waits, runs, with its remaining
work, or they are in a tool call; the pool with its items and their recency order) is a function of the initial state
and of the first $\nu$ blind records. So are the server's candidate and its delay.
\item\label{GB:path-b} In $\mathfrak Y$, Lemma~\ref{A:ST-A1} holds on every path. For a follow-up $q$ such that at most
$n$ sessions are active at every event state of its window, Lemmas~\ref{appS:lem-room} and~\ref{appS:lem-counts} hold
(part (c) of the latter at the event states of the window). If event $\mu$ is a final completion and at most $n$
sessions are active just before it, the follow-ups whose window contains the event state just before event $\mu$
number at most $n-1$.
\item\label{GB:path-c} In $\mathfrak Y_n$ every request that is sent is admitted and completes in finite time, and
almost surely every admitted session ends.
\end{enumerate}
\end{lemma}
\begin{proof}
\ref{GB:path-a} Induction over $\nu$; this replaces Step~0 of the proof of Lemma~\ref{appS:lem-rep}, which is written
for the labels admitted in arrival order. An arrival record adds the session to the waiting set. A gate record moves
the named session to the active set, where it sends turn~1, or removes it. The end of a tool call sends the next turn
of the named session. A completion record names the session and the turn and says whether it is final, which fixes
whether the session ends, whether a tool call starts and (free mode) whether the item is inserted. Between two events
the remaining works change under (PS) by an amount fixed by the state and the elapsed time. The pool admissions, hit
decisions and evictions that follow an event are fixed by the rules of the model from the state, the sizes and the
costs, which depend on the turn index only. A turn count enters only through the flag ``final''.

\ref{GB:path-b} The proof of Lemma~\ref{A:ST-A1} uses only first-come first-served admission without skipping in the
order $\prec$ of the sends, LRU eviction on demand with no refresh, one outstanding request and one item per session,
(H1), (H2), (Inv). These hold by \ref{GB:RG2}; a refused session never enters $\prec$ and holds no item. The count of
Lemma~\ref{C:G1-Lem31}(i) to (iii) and the identity of (iv) use only that the active set changes at admissions and
final completions, that a session sends only while active, and that $L_q$ is a non-final completion and $S_q$ a send;
a refusal changes neither the active set nor any request, and the bound $|\mathrm{Act}(S_q^-)|\le n$ of (iv) is the
hypothesis. So the proofs of Lemmas~\ref{appS:lem-room} and~\ref{appS:lem-counts} hold word for word (an arrival, a
gate action or a refusal does not change the number of other sessions in a tool call). The last claim is the count in
the proof of Lemma~\ref{C:T3-LemS2}.

\ref{GB:path-c} As in the first sentence of the proof of Theorem~\ref{appS:thm-ps}: at most $n$ requests are
outstanding, so a running request is served at rate at least $1/n$; the head of the pool queue is admitted at the
latest when no request runs ($e\le\Emax\le\poolM$), and no other request is admitted while it waits; at most $n-1$
requests precede a given one in $\prec$. A session has at most $K$ requests and $K-1$ tool calls, each finite almost
surely.
\end{proof}

\begin{lemma}[Blind history under a record gate]\label{GB:lem-blind}
For every member of $\mathfrak Y$, with $\mathfrak B_\nu$ of \ref{GB:RG3}, parts (i) to (vi) of
Lemma~\ref{appS:lem-blind} hold, with family (iv) made of the random-count sessions that have not ended, waiting,
refused and not yet arrived ones included. The same holds at a stopping index.
\end{lemma}
\begin{proof}
The proof of Lemma~\ref{appS:lem-blind}, with two changes. \emph{Start.} $\mathfrak B_0=\sigma(U_G)$ and $U_G$ is
independent of the data by \ref{GB:RG3}, so the statement holds for $\nu=0$. \emph{Step.} By \ref{GB:RG4} and
Lemma~\ref{GB:lem-path}\ref{GB:path-a}, the gate's candidate (its delay and its action), the server's candidate with
its delay, the next burst time and the list of the clocks in progress are $\mathfrak B_\nu$-measurable. Given
$\mathfrak B_\nu$ the delay to event $\nu+1$ is $\min(c,X)$, with $c$ the least of the three $\mathfrak
B_\nu$-measurable delays (gate, server, burst) and $X$ the residuals of the clocks in progress; which constant attains
$c$ is fixed by the order at equal times. The elementary fact of that proof applies as there. The one new case is a
gate action: it reads no random variable ($T_j$ stays in family (iv) with $\kappa=0$ and is never read for a refused
session), and no clock starts or stops. The other cases are those of the proof of Lemma~\ref{appS:lem-blind}.
\end{proof}

\begin{lemma}[The admitted sessions, in the order of their admission, are an i.i.d.\ sample]\label{GB:lem-marks}
In $\mathfrak Y$, let $j_1,j_2,\dots$ be the random-count sessions in the order of their admissions and
$\alpha\le\infty$ their number. Put $\Xi_a=(T_{j_a},(Z_{j_a,k})_{k<K})$ for $a\le\alpha$ and $\Xi_a=\Xi^\circ_a$ for
$a>\alpha$, where the $\Xi^\circ_a$ are i.i.d.\ copies of $(T,(Z_k)_{k<K})$ ($T$ with its law, the $Z_k$ i.i.d.\
$\mathrm{Exp}(\bar z)$ and independent of $T$), independent of everything else. Then $(\Xi_a)_{a\ge1}$ is i.i.d.\ with
that law. So, almost surely on $\{\alpha=\infty\}$, $\frac1A\sum_{a\le A}f(\xi_a)\to Ef(T)$ for $\xi_a=T_{j_a}$ and
every $f$, and $\frac1A\sum_{a\le A}Y_a\to W_h+D$ for $Y_a=c^m_1+\sum_{k=2}^{\xi_a}c^h_k+\sum_{k<\xi_a}Z_{j_a,k}$.
\end{lemma}
\begin{proof}
Let $\mathfrak B'_\nu$ be generated by $\mathfrak B_\nu$ and by the marks $(T_j,(Z_{j,k})_{k<K})$ of the random-count
sessions admitted at the first $\nu$ events. We claim that, given $\mathfrak B'_\nu$: (a) the residuals of the tool
calls in progress of given-count sessions and their later tool times are i.i.d.\ $\mathrm{Exp}(\bar z)$; (b) the
Poisson epochs after $t_\nu$ form a Poisson($\lambda$) process; (c) the marks of the random-count sessions not admitted
by event $\nu$ are i.i.d.\ with the law of $(T,(Z_k)_{k<K})$; and (a), (b), (c) are independent. For $\nu=0$ this is
\ref{GB:RG3}. Assume it for $\nu$. The gate's candidate is $\mathfrak B_\nu$-measurable, hence $\mathfrak
B'_\nu$-measurable; so are the server's candidate, the ends of the tool calls of the admitted random-count sessions
(their tool times are in $\mathfrak B'_\nu$) and whether their next completion is final. So the delay to event
$\nu+1$ is the minimum of a $\mathfrak B'_\nu$-measurable constant and of the independent exponential clocks of (a) and
(b), and record $\nu+1$ is a function of $\mathfrak B'_\nu$-measurable quantities, of this minimum and of the
minimizer. By the elementary fact of the proof of Lemma~\ref{appS:lem-blind} the excesses of the other clocks stay
independent exponentials, and the marks of (c), independent of the clocks given $\mathfrak B'_\nu$, are independent of
record $\nu+1$. If event $\nu+1$ admits a random-count session $j$, its mark is one of (c): given $\mathfrak B'_\nu$
and record $\nu+1$ it has the law of $(T,(Z_k))$ and is independent of the other marks of (c), of (a) and of (b).
Adding it gives the claim for $\nu+1$; in the other cases nothing is added.

Let $\nu_a$ be the index of the admission of $j_a$ ($\infty$ if $a>\alpha$). Fix $a$, bounded measurable
$f_1,\dots,f_a$ and $\nu\ge0$. On $\{\nu_a=\nu+1\}$ the marks $\Xi_1,\dots,\Xi_{a-1}$ belong to sessions admitted at
the first $\nu$ events, so $\mathbf 1\{\nu_a=\nu+1\}\prod_{b<a}f_b(\Xi_b)$ is measurable with respect to $\mathfrak
B'_\nu\vee\sigma(\text{record }\nu+1)$, and given this $\sigma$-field, on the event that record $\nu+1$ admits a
random-count session, that session's mark has the law of $(T,(Z_k))$. Hence
$E[\mathbf 1\{\nu_a=\nu+1\}\prod_{b\le a}f_b(\Xi_b)]=E[\mathbf 1\{\nu_a=\nu+1\}\prod_{b<a}f_b(\Xi_b)]\,Ef_a(\Xi^\circ_1)$.
Sum over $\nu$; on $\{\nu_a=\infty\}$, $\Xi_a=\Xi^\circ_a$ is independent of $\Xi_1,\dots,\Xi_{a-1}$ and of that event.
So $E\prod_{b\le a}f_b(\Xi_b)=E[\prod_{b<a}f_b(\Xi_b)]\,Ef_a(\Xi^\circ_1)$, and induction over $a$ gives the claim. The
strong laws are those of an i.i.d.\ sequence ($EY_1=W_h+D$).
\end{proof}

\begin{proposition}[Window bound for regular follow-ups]\label{GB:prop-window}
Take a member of $\mathfrak Y$ and $n\ge1$. Let $\hat\nu$ be a stopping index such that, on $\{\hat\nu<\infty\}$,
event $\hat\nu$ is the completion of a non-final turn $k$ of a session $i$. Then for every integer $\theta\ge0$ and real
$c$ (both may be $\mathfrak B_{\hat\nu}$-measurable), on $\{\hat\nu<\infty\}$, with $q=(i,k+1)$,
\begin{multline*}
P\big(q\text{ is $n$-regular, }\bar e_1\theta+\Phi(N_q,Y_q)>c\ \big|\ \mathfrak B_{\hat\nu}\big)\\
\le\ \tau_n(c-\bar e_1\theta).
\end{multline*}
\end{proposition}
\begin{proof}
The proof of Proposition~\ref{appS:prop-window}(b), with the index $\nu_g$ removed and two changes. Let $\nu_1$ be the
index of the send of $q$ (finite almost surely: the tool time is finite and the path is locally finite), and let $\chi$ be the first index $\nu\in[\hat\nu,\nu_1)$ after which more than $n$ sessions
are active or some active session is a given-count session ($\chi=\infty$ if there is none). Then $\{\chi\le\nu\}\in
\mathfrak B_\nu$, and $q$ is $n$-regular if and only if $\chi=\infty$. \emph{First change:} $V_\nu=0$ for $\nu\ge\chi$;
otherwise $V_\nu$ is as there. \emph{Second change:} one more kind of next event, a gate action. A refusal changes
nothing; an admission leaves $(N,Y,d)$ unchanged, since the admitted session sends turn~1 and is not in a tool call;
if it makes $\chi=\nu+1$, then $V_{\nu+1}=0\le V_\nu$. For $\hat\nu\le\nu<\nu_1\wedge\chi$ at most $n$ sessions are
active, all of them random-count sessions, an arrival (a Poisson epoch or a burst) only joins the waiting set, and
cases (1) to (3) of that proof hold as written, with
Lemma~\ref{GB:lem-blind} in place of Lemma~\ref{appS:lem-blind} and Lemma~\ref{GB:lem-path}\ref{GB:path-b} for
$d_\nu\ge1$. So $(V_{\hat\nu+b})_b$ is a bounded supermartingale, constant from $b=(\nu_1\wedge\chi)-\hat\nu$ on, with
limit $\mathbf 1\{\chi=\infty\}\mathbf 1\{\Phi(N_q,Y_q)>c-\bar e_1\theta\}$, and the bound follows as there
($V_{\hat\nu}\le U(0,0,n-1)=\tau_n(c-\bar e_1\theta)$).
\end{proof}

\paragraph{Lanes.} In place of the slots of App.~\ref{appS:slots}, which need the bound at all times, give every
$n$-startable follow-up $q$ a \emph{lane} in $\{1,\dots,n\}$ at $L_q$: the least one not held by an $n$-startable
follow-up whose window is open at $L_q$. Such follow-ups belong to active sessions other than $i$ in a tool call just
after $L_q$, at most $n-1$, so a lane is free; two follow-ups on one lane have disjoint windows; and the index
$L^{\ell,a}$ of the $a$-th window opened on lane $\ell$ is a stopping index for $(\mathfrak B_\nu)$. The proof of
Lemma~\ref{appS:lem-slots} uses of the slots only these two facts, so the lemma holds in $\mathfrak Y$ with lanes, the
history of \ref{GB:RG3} and the sum over the $n$-startable follow-ups of $R_m$ (all of them, in $\mathfrak Y_n$).

\begin{theorem}[The miss share under a count-bounded record gate, whether the excess waits or is refused]\label{GB:thm}
Assume \ref{appS:H5}, \ref{appS:H6}, keep or free mode, $\poolM\ge\Emax$, $n\ge1$ and
$\theta\in\{0,\dots,n-1\}^{K-1}$; $u_K$, $w_K$, $\bar m_n$, $\varepsilon_n$ are those of Theorem~\ref{appS:thm-ps}.
\begin{enumerate}[label=(\alph*),ref=(\alph*),leftmargin=*,itemsep=1pt]
\item\label{GB:thm-a} (Every record gate.) For every member of $\mathfrak Y$, almost surely on $\Omega_{\rm fu}$,
\begin{multline*}
\limsup_{m\to\infty}\frac1m\Big(|\mathrm{Miss}_m|-|\mathrm{NR}_m|-(n-1)u_K(\theta)E^K_m\\
-\sum_{q\in R_m}\tau_n\big(\rho_{k_q}(n)-\bar e_1\theta_{k_q}\big)\Big)\le0 .
\end{multline*}
\item\label{GB:thm-b} (Hits, at every arrival rate.) For every member of $\mathfrak Y_n$ and every $\lambda>0$, almost
surely on $\Omega_{\rm fu}$, $\limsup_m|\mathrm{Miss}_m|/m\le\varepsilon_n(\theta)$: the constant of the cap.
\item\label{GB:thm-c} (No trap among infinitely many follow-ups.) If $\varepsilon_n(\theta)<1$ for some $\theta$, in
particular if $\rho_1(n)\ge\bar e_1(n-1)$, then $P(\mathcal T\cap\Omega_{\rm fu})=0$ for every member of
$\mathfrak Y_n$ and every $\lambda>0$.
\item\label{GB:thm-d} (When $\Omega_{\rm fu}$ is sure.) For a member of $\mathfrak Y_n$, $P(\Omega_{\rm fu})=1$ if and
only if the gate almost surely admits infinitely many sessions; this holds for the cap and for $\mathrm{SHED}_n$. Off
$\Omega_{\rm fu}$ the event $\mathcal T$ holds trivially.
\item\label{GB:thm-e} (Miss work.) For every member of $\mathfrak Y_n$, almost surely, with $\mathrm{Miss}(t)$ the
follow-ups sent by $t$ that miss, $A(t)$ the number of random-count sessions admitted by $t$ and $\xi_a$ their turn
counts in the order of admission,
\begin{multline*}
\sum_{q\in\mathrm{Miss}(t)}\Delta_{k_q+1}\le C\\
+(n-1)w_K(\theta)\,\#\{a\le A(t):\xi_a=K\}\\
+\sum_{k=1}^{K-1}\Delta_{k+1}\tau_n\big(\rho_k(n)-\bar e_1\theta_k\big)\\
\times\#\{a\le A(t):\xi_a\ge k+1\}+o(A(t)+1),
\end{multline*}
with $C$ finite almost surely; $o(A(t)+1)$ is a term $r(t)$ such that for every $\epsilon>0$ there is an almost surely
finite $C_\epsilon$ with $r(t)\le\epsilon(A(t)+1)+C_\epsilon$ for all $t$. So the right side is $A(t)(\bar
m_n(\theta)+o(1))+C$ when $A(t)\to\infty$.
\end{enumerate}
\end{theorem}
\begin{proof}
\emph{The miss indicator.} For a follow-up $q=(i,k+1)$ put $\zeta_q=\mathbf 1\{q\text{ is $n$-regular}\}\mathbf
1\{\bar e_1\theta_k+\Phi(N_q,Y_q)>\rho_k(n)\}$. Let $q$ be $n$-regular. If $E^{\rm old}_q\le\theta_k$ and $\zeta_q=0$,
then by~\eqref{appS:eq-cost} and Lemma~\ref{appS:lem-room} (both hold for $q$ by Lemma~\ref{GB:lem-path}\ref{GB:path-b})
$q$ does not miss. So if an $n$-regular $q$ misses, then $\zeta_q=1$ or $E^{\rm old}_q\ge\theta_k+1$; as $E^{\rm
old}_q\le n-1$, the second case needs $\theta_k<n-1$, and then $\mathbf 1\{E^{\rm old}_q\ge\theta_k+1\}\le u_K(\theta)
E^{\rm old}_q$. Hence
\begin{multline}\label{GB:eq-miss}
|\mathrm{Miss}_m|\le|\mathrm{NR}_m|+u_K(\theta)\textstyle\sum_{q\in R_m,\ n\text{-regular}}E^{\rm old}_q\\
+\textstyle\sum_{q\in R_m}\zeta_q .
\end{multline}
A completion of a turn $K$ counted in $E^{\rm old}_q$ is before the $m$-th send, and by
Lemma~\ref{GB:lem-path}\ref{GB:path-b} it lies in the windows of at most $n-1$ regular follow-ups (at most $n$ sessions
are active just before it, since the window of a regular $q$ contains that event state). So the middle sum is at most
$(n-1)E^K_m$.

\emph{The strong law.} A follow-up that is not $n$-startable has $\zeta_q=0$. For the $n$-startable ones,
Proposition~\ref{GB:prop-window} at the stopping index $L^{\ell,a}$ (with $k$, $\theta_k$ and $\rho_k(n)$ read in
$\mathfrak B_{L^{\ell,a}}$) gives $E[\zeta_q\mid\mathfrak B_{L^{\ell,a}}]\le p_q:=\tau_n(\rho_{k_q}(n)-\bar e_1\theta_{k_q})$,
and $\zeta_q$ is read in the history at $S_q$. Lemma~\ref{appS:lem-slots} with lanes and weights~1 gives
$\sum_{q\in R_m}\zeta_q\le\sum_{q\in R_m}p_q+o(m)$ almost surely on $\Omega_{\rm fu}$. With~\eqref{GB:eq-miss} this is
\ref{GB:thm-a}.

\ref{GB:thm-b} The step ``$\nu_g<\infty$; every arriving session passes the gate'' of the proof of Theorem~\ref{appS:thm-ps} uses that
none is refused and the first-in first-out order; it is replaced by a count. In $\mathfrak Y_n$ a follow-up is not
$n$-regular only if a given-count session is active at some event state of its window, or it was in a tool call,
waiting or running at time~$0$. There are $N_0+B$ given-count sessions ($N_0$ initial and $B$ burst
ones); each that is admitted is active on an interval
that is finite almost surely (Lemma~\ref{GB:lem-path}\ref{GB:path-c}) and holds finitely many events; the follow-ups
whose window opens in it are finitely many, and those whose window is open at its admission belong to distinct
sessions in a tool call, at most $n-1$. So $|\mathrm{NR}_m|\le C_1<\infty$ almost surely, for all $m$. The step ``the
sessions admitted are the first $A$ in arrival order, with i.i.d.\ turn counts'' uses the same two facts; it is
replaced by Lemma~\ref{GB:lem-marks}. Let $A$ be the number of random-count sessions admitted before the $m$-th send and
$\xi_1,\dots,\xi_A$ their turn counts in the order of admission. At most $n$ of them have not ended and each that has
ended has sent its $\xi_a-1$ follow-ups, so $m\ge\sum_{a\le A}(\xi_a-1)-n(K-1)$; the follow-ups of index $k+1$ in $R_m$
number at most $(N_0+B)+\#\{a\le A:\xi_a\ge k+1\}$, and $E^K_m\le(N_0+B)+\#\{a\le A:\xi_a=K\}$. The step ``$A\to
\infty$'' uses that none is refused; it is replaced by the event $\Omega_{\rm fu}$, on which $A\to\infty$ as
$m\to\infty$ (finitely many sessions send finitely many follow-ups). By Lemma~\ref{GB:lem-marks} the three counts are
$A(G_{k+1}+o(1))$, $A(G_K+o(1))$ and $A(E[T-1]+o(1))$, with $E[T-1]\ge G_2>0$, so $A\le m(1/E[T-1]+o(1))$, and
\ref{GB:thm-a} gives $|\mathrm{Miss}_m|/m\le\varepsilon_n(\theta)+o(1)$.

\ref{GB:thm-c} Every sent follow-up is admitted (Lemma~\ref{GB:lem-path}\ref{GB:path-c}). On $\Omega_{\rm fu}$, if
$\varepsilon_n(\theta)<1$, \ref{GB:thm-b} gives infinitely many hits, at unbounded times (local finiteness), so
$\mathcal T$ fails. The
sufficient condition is computed in the proof of Theorem~\ref{appS:thm-ps}(ii).

\ref{GB:thm-d} If finitely many sessions are admitted, finitely many follow-ups are sent. If infinitely many are
admitted, infinitely many are random-count sessions, and by Lemma~\ref{GB:lem-marks} and the second Borel-Cantelli
lemma infinitely many of them have $\xi_a\ge2$ ($G_2>0$); each sends turn~2 at a finite time
(Lemma~\ref{GB:lem-path}\ref{GB:path-c}). The cap: the first paragraph of the proof of Theorem~\ref{appS:thm-ps}.
$\mathrm{SHED}_n$: after any admission the active sessions end in finite time, and when fewer than $n$ are active the
next arrival is admitted. Off $\Omega_{\rm fu}$ no follow-up is sent after some time, which is $\mathcal T$.

\ref{GB:thm-e} Fix $t$ and let $m=\mathrm{FU}(t)$, so that $R_m$ is the set of the follow-ups sent by $t$.
\emph{Each miss is charged.} A miss $q\in R_m$ that is not $n$-regular has $\Delta_{k_q+1}\le\Delta_{\max}$. For an
$n$-regular miss, by the first paragraph $\zeta_q=1$, or $\theta_k<n-1$ and $\Delta_{k+1}\le\Delta_{k+1}E^{\rm
old}_q/(\theta_k+1)\le w_K(\theta)E^{\rm old}_q$. So the left side is at most $\Delta_{\max}|\mathrm{NR}_m|+
w_K(\theta)\sum_{q\in R_m,\ n\text{-regular}}E^{\rm old}_q+\sum_{q\in R_m}\Delta_{k_q+1}\zeta_q$. \emph{The first two
terms.} $|\mathrm{NR}_m|\le C_1$ (proof of \ref{GB:thm-b}). By the pair count the middle sum is at most $n-1$ times the
number of completions of a turn $K$ by $t$, which is at most $(N_0+B)+\#\{a\le A(t):\xi_a=K\}$. \emph{The third term.}
Put $r_m=\sum_{q\in R_m,\ n\text{-startable}}\Delta_{k_q+1}(\zeta_q-p_q)$. The weights $\Delta_{k_q+1}\in[0,
\Delta_{\max}]$ and the $p_q$ are functions of $k_q$, read in $\mathfrak B_{L^{\ell,a}}$, so Lemma~\ref{appS:lem-slots}
with lanes gives $\limsup_mr_m/m\le0$ on $\Omega_{\rm fu}$. Hence for every $\epsilon>0$ there is an almost surely
finite $C'_\epsilon$ with $r_m\le\epsilon m+C'_\epsilon$ for all $m$: on $\Omega_{\rm fu}$ take $m_\epsilon$ with
$r_m\le\epsilon m$ for $m\ge m_\epsilon$ and $C'_\epsilon=\Delta_{\max}m_\epsilon$ ($|r_m|\le\Delta_{\max}m$); off
$\Omega_{\rm fu}$ finitely many follow-ups are sent, say $m_\infty$, and $C'_\epsilon=\Delta_{\max}m_\infty$. As
$p_q\ge0$, $\sum_{q\in R_m}\Delta_{k_q+1}\zeta_q\le r_m+\sum_k\Delta_{k+1}\tau_n(\rho_k(n)-\bar e_1\theta_k)
\#\{q\in R_m:k_q=k\}$, and a session sends its follow-up of index $k+1$ at most once and only if its turn count is at
least $k+1$, so $\#\{q\in R_m:k_q=k\}\le(N_0+B)+\#\{a\le A(t):\xi_a\ge k+1\}$. \emph{The remainder.}
$m\le(K-1)(N_0+B+A(t))$; with $\epsilon/(K-1)$ in place of $\epsilon$,
$r(t):=r_{\mathrm{FU}(t)}\le\epsilon(A(t)+1)+C_\epsilon$ with $C_\epsilon=\epsilon(N_0+B)+C'_{\epsilon/(K-1)}$.
\emph{Sum.} This is \ref{GB:thm-e} with $C=\Delta_{\max}C_1+(N_0+B)\big((n-1)w_K(\theta)+\sum_k\Delta_{k+1}\tau_n(
\rho_k(n)-\bar e_1\theta_k)\big)$. When $A(t)\to\infty$, Lemma~\ref{GB:lem-marks} and the definition of $\bar
m_n(\theta)$ give the last claim.
\end{proof}

Besides the three steps of the proof of Theorem~\ref{appS:thm-ps} replaced in (b), two uses of the first-in first-out gate sit behind
citations there and are replaced too: the blind state as a function of the records (Step~0 of the proof of
Lemma~\ref{appS:lem-rep}; Lemma~\ref{GB:lem-path}\ref{GB:path-a}) and the hit rule, which the subsections above transfer only to
classes without refusal (Lemma~\ref{GB:lem-path}\ref{GB:path-b}). Parts (iii) and (iv) of Theorem~\ref{appS:thm-ps}
are about the cap and are not claimed for $\mathfrak Y_n$.

\paragraph{In the calibrated model.} At the \num{GBPOOL300}-token pool, Theorem~\ref{GB:thm} covers every count-bounded record
gate with $n=\num{CSNSTAR300}$ (almost surely on $\Omega_{\rm fu}$ at least \num{CSHITB300} of the follow-ups hit in
the long run, and $P(\mathcal T\cap\Omega_{\rm fu})=0$) and with $n=\num{CSNHAT300}$ (at least \num{GBHIT8R} hit). It says nothing for
$n>\num{CSNHAT300}$, in particular at $n=\num{BSTCAPN}$, the number of the cap and of the shedding arm of the test of
App.~\ref{app:base}: there every room $\rho_k(n)$ is negative, so $\varepsilon_n(\theta)\ge1$ for every $\theta$
(with equality when every $\theta_k=n-1$; App.~\ref{GB:S-num}).

\paragraph{Shedding at $n$.}
\begin{theorem}[Shedding at $n$]\label{GB:thm-shed}
Assume \ref{appS:H5}, \ref{appS:H6} and the gate $\mathrm{SHED}_n$, $n\ge1$, $\lambda>0$, started with at most $n$
sessions under way and nobody waiting. Let $N(t)$, $A(t)$ and $R^{\rm ref}(t)=N(t)-A(t)$ be the numbers of fresh
sessions that arrive, are admitted and are refused by $t$, $E(t)$ the number of sessions ended by $t$, and
$\mathrm{Full}(t)$ the time in $[0,t]$ with $n$ sessions under way. Almost surely:
\begin{enumerate}[label=(\roman*),ref=(\roman*),leftmargin=*,itemsep=1pt]
\item\label{GB:shed-i} infinitely many follow-ups are sent, the long-run miss share is at most $\varepsilon_n(\theta)$
for every $\theta$, and if some $\varepsilon_n(\theta)<1$ the trap has probability zero;
\end{enumerate}
\end{theorem}
\noindent The proof is in App.~\ref{GB:S-shed}.

\paragraph{Not claimed.} Theorem~\ref{appS:thm-any}(ii) for record gates: its race step
(Proposition~\ref{appS:prop-window}(a), Lemma~\ref{appS:lem-det}(c), which rests on Lemma~\ref{D:T1-LemR}, used for
$\mathfrak X_n$ only) is not redone for a general gate. Theorem~\ref{GB:thm} is not claimed for rules that bound no
count or for rules that park.

%% file: sections/lean/unified_appG_ext.tex
\subsection{Active-session shedding at \texorpdfstring{$n$}{n}: proof of Theorem~\ref{GB:thm-shed}}\label{GB:S-sec}
This section completes App.~\ref{GB:sec} above. The model and the classes $\mathfrak Y$ and $\mathfrak Y_n$ of record gates
(Definition~\ref{GB:def}) are those of that subsection. Every statement is about the model of Theorem~\ref{appS:thm-ps}; none is about an engine.

\subsubsection{Shedding at \texorpdfstring{$n$}{n}: proof of Theorem~\ref{GB:thm-shed}}\label{GB:S-shed}
Notation as in Theorem~\ref{GB:thm-shed}. Under $\mathrm{SHED}_n$ nobody waits.

\begin{proof}[Proof of Theorem~\ref{GB:thm-shed}]
\ref{GB:shed-i} Theorem~\ref{GB:thm}\ref{GB:thm-b} to~\ref{GB:thm-d}; $\mathrm{SHED}_n$ is a member of $\mathfrak Y_n$.
\end{proof}

\subsubsection{Numbers at the \texorpdfstring{\num{GBPOOL300}}{300,000}-token pool}\label{GB:S-num}
The calibrated model of App.~\ref{appS:setting} (keep mode, $K=\num{GBMODK}$, $\bar h=\num{GBMODHBAR}$, $e_k=x_k=\num{GBMODE1}+\num{GBMODG}(k-1)$ tokens,
$\Emax=\num{GBMODEMAX}$), rates in units of \lref. Lower bounds are rounded down and upper bounds up. $\varepsilon_n$ is the
least value of $\varepsilon_n(\theta)$, which is attained with one threshold for all $k$: $u_K(\theta)$ depends on the
least $\theta_k$ only, and $\tau_n(\rho_k(n)-\bar e_1\theta_k)$ does not decrease when $\theta_k$ grows. $\tau_n$
and $\varepsilon_n$ are evaluated in exact fractions; $\lambda_B$ and
the ceiling $\min(n/(D+W_h),1/W_h)$ in floating point and rounded to the safe side.
At $n=\num{CSNSTAR300}$ the least $\varepsilon_n$ is at most \num{GBEPS7}, the long-run hit share at least
\num{CSHITB300} and $\lambda_B(n)$ at least \num{CSRB300}\,\lref{}; at $n=\num{CSNHAT300}$ they are at most
\num{GBEPS8}, at least \num{GBHIT8} and at least \num{GBRB8}\,\lref{}.
For $n>\num{CSNHAT300}$ every room is negative ($\rho_1(9)=\num{GBRHO1N9}$) and $\varepsilon_n=1$. At
$n=\num{BSTCAPN}$ every $\tau_{\num{BSTCAPN}}$ is $1$, so every follow-up is charged as a miss and
$\lambda_B(\num{BSTCAPN})=\big(W_m+D/(\num{BSTCAPN}\,\beta_{\num{BSTCAPN}})\big)^{-1}$.

%% file: sections/lean/appFleetTheory.tex
\providecommand{\supp}[1]{\ref*{S-#1}}
\providecommand{\psref}[1]{\ifcsname r@#1\endcsname\ref{#1}\else\ref{#1}\fi}

\section{Multi-Replica Routing Cascades and Pooled Admission-Cap Theory}\label{FT:sec}

All theorems proved earlier in App.~\ref{app:model}, App.~\ref{app:capproofs} and this appendix are single-replica
($R=1$) statements. Here we define the multi-replica extension for $R\ge2$ parallel replicas of \modelK{} sharing an
arrival stream behind a router or external gate, and prove five model results:
(1)~a pathwise multi-replica miss certificate separating the cold-migration miss penalty from target-replica congestion
(Lemma~\ref{FT:lem-cert});
(2)~the necessary fleet work-saving share above the fleet all-miss boundary
$\Lambda_c:=\lmiss\sum_{r=1}^R\mu_{*,r}$ (Proposition~\ref{FT:prop-work});
(3)~an uncapped routing dichotomy showing that while proportional sticky routing (and subcritical burst diversion) keeps
every replica empty a positive fraction of the time below $\Lambda_c$, above $\Lambda_c$ load-oblivious proportional
sticky and deterministic cyclic/round-robin routing trap all $R$ replicas simultaneously almost surely, whereas an
uncapped asymmetric pack-and-spill session router recovers from every finite initial and burst state and, where the
hit-share bound is below one, protects $R-1$ replicas at every arrival rate $\lambda>0$ (Theorem~\ref{FT:thm-uncapped});
(4)~pooled free-slot per-replica caps without refusals, achieving the per-replica long-run hit-share bound at every
$\lambda>0$ and additive weak stability below $\Lambda_B(n_1,\dots,n_R)=\sum_{r=1}^R\lambda_{B,r}(n_r)$ under processor
sharing and below $R\,\lambda_A(n,\theta)$ on homogeneous fleets for every server obeying (W$_\mu$) and (I), together
with the operational converse above $\Lambda_{\mathrm{ceil}}(n_1,\dots,n_R)$ (Theorem~\ref{FT:thm-pooled}); and
(5)~the failure of a single global cap $N_{\mathrm{glob}}$ placed ahead of sticky routing (Proposition~\ref{FT:prop-global}).
Every statement is about \modelK{}; none is about an engine.

\subsection{Multi-replica model and necessary fleet bounds}\label{FT:sec-model}

Fix an integer $R\ge2$ and pools $\poolM_1,\dots,\poolM_R\ge\Emax$. Single-replica quantities ($2\le K<\infty$, turn
counts $T_j\in\{1,\dots,K\}$, $G_k=P(T\ge k)$, $h_\kappa=P(T=\kappa\mid T\ge\kappa)$, $\bar h=\max_{\kappa<K}h_\kappa$,
reservations $e_{j,k}$ and items $x_{j,k}$ obeying (H1) and (H2) with
$0<e_{\min}\le e_{j,1}\le\dots\le e_{j,K}\le\Emax\le\min_r\poolM_r$ and $0<x_{\min}\le x_{j,k}\le e_{j,k}$, costs
$0<c^h_k\le c^m_k$ with $c^h_1=c^m_1$, $\Delta_k=c^m_k-c^h_k$ for $k\ge2$, $c_{\min}=\min_kc^h_k$,
$W_m=\sum_{k=1}^KG_kc^m_k=1/\lmiss$, $W_h=c^m_1+\sum_{k=2}^KG_kc^h_k$, $\Wmax=\sum_{k=1}^Kc^m_k$,
$D=E[T-1]\bar z$) are those of Definition~\ref{A:modelK} and App.~\ref{appN:setting}.

\begin{definition}[Multi-replica lossless controls $\mathfrak L^{(R)}$]\label{FT:def-L}
An $R$-replica process belongs to $\mathfrak L^{(R)}$ if it satisfies:
\begin{enumerate}[label=(FL\arabic*),ref=(FL\arabic*),leftmargin=*,itemsep=1pt]
\item\label{FT:FL1} \emph{Driving data.} Fresh sessions arrive at the epochs of a Poisson($\lambda$) process ($\lambda>0$),
numbered $m=1,2,\dots$ in arrival order, with $N(t)$ epochs in $(0,t]$; in addition there are $B<\infty$ deterministic
burst sessions $b_1,\dots,b_B$ at deterministic times $\le t_B$ ($t_B=0$ if $B=0$), and $N_0<\infty$ deterministic
initial sessions $\iota_1,\dots,\iota_{N_0}$ (carrying given target replicas whenever pre-assigned). Fresh turn counts
$(T_m)_{m\ge1}$ are i.i.d.\ in $\{1,\dots,K\}$; fresh size vectors $((e_{m,k},x_{m,k})_{k\le K})_{m\ge1}$ are i.i.d.\
obeying (H1) and (H2), while initial and burst turn counts and size vectors are given and obey (H1) and (H2); post-$0$
tool times $(Z_c)_{c\in\mathcal C\setminus\mathcal C_0}$ are finite almost surely (under (K$_{\rm fm}$), i.i.d.\ of law
$P_Z$ with $\bar z=EZ<\infty$, independent of the almost surely finite initial residuals $(Z_c)_{c\in\mathcal C_0}$,
whose per-replica subvectors $((Z_c)_{c\in\mathcal C_{0,r}})_{r=1}^R$ are mutually independent); system randomness
$U=(U_G,U_1,\dots,U_R)$ has mutually independent components; and the five families (Poisson epochs, turn counts, size
vectors, tool times, and $U$) are mutually independent ((P5)).
\item\label{FT:FL2} \emph{Control and routing without refusal.} No session is refused: every session stays present from
its arrival (time~$0$ for initial sessions) until its final turn $(j,T_j)$ completes. Each turn $(j,k)$ ($1\le k\le T_j$),
if sent, has a send time $S_{j,k}$ and a target replica $r(j,k)\in\{1,\dots,R\}$ satisfying
$S_{j,1}\ge\mathrm{arrival}(j)$ and $S_{j,k+1}\ge L_{j,k}+Z_{j,k}$ for $k<T_j$, where $L_{j,k}>A_{j,k}\ge S_{j,k}$ are
its completion and pool-admission times on replica $r(j,k)$. A session has at most one outstanding (sent, not completed)
request across the fleet, and holds no request and no item before $S_{j,1}$. Under \emph{session-sticky routing},
$r(j,k)=r(j,1)$ for all $k\le T_j$.
\item\label{FT:FL3} \emph{Per-replica engine rules and initial consistency.} Events at equal timestamps are ordered by a
fixed total event order on the path respecting $S_{j,k}<A_{j,k}<L_{j,k}<S_{j,k+1}$. Each replica $r\in\{1,\dots,R\}$ has
pool $\poolM_r\ge\Emax$ and its own send-event order $\prec_r$ on requests routed to $r$ (initial waiting and running
requests on $r$ carry a given order preceding all later sends to $r$, and satisfy (IS) on $r$; each pre-$0$ completed
turn $(i,k')$ of an initial session had at most one historical replica $r(i,k')\in\{1,\dots,R\}$, and at $t=0$ an
initial idle item of $i$ tagged with turn $k'$ can reside only on $r(i,k')$ with recency before~$0$). At every event
state each replica $r$ holds the reservations $e_q$ of requests running on $r$ and at most one idle item per session on
$r$, tagged with the turn index $k$ that produced it and its insertion event on $r$ as recency, obeying
$\sum_{q\ \text{running on }r}e_q+\sum_{\text{idle on }r}x\le\poolM_r$ ((Inv$_r$)). Pool admission on $r$ is FCFS
without skipping in $\prec_r$. At the admission on $r$ of $q=(j,k)$: if $j$ holds a resident idle item on $r$, that item
is removed from $r$'s idle set; $q$ \emph{hits} if and only if $k\ge2$ and that removed item was produced by turn $k-1$
of $j$ (whole-context match; turn~$1$ always misses); then idle items on $r$ are evicted in increasing recency on $r$
until (Inv$_r$) holds with $e_q$ added. At the completion of $(j,k)$ on $r$ (every $k$ in keep mode; $k<T_j$ in free
mode), turn $k$'s item of size $x_{j,k}$ is inserted idle into $r$'s pool. Idle items are never refreshed.
\item\label{FT:FL4} \emph{Work and rates.} Work rule (C): on replica $r$, an admitted request $q=(j,k)$ receives work
$w_q=c^h_k$ on a hit and $w_q=c^m_k$ on a miss, served at rate $\sigma_{r,q}(t)\ge0$ while running on $r$ (and $0$
otherwise) with replica total rate $\sigma_r(t)=\sum_q\sigma_{r,q}(t)\le\mu_{*,r}$ ($0<\mu_{*,r}<\infty$), completing
when received service reaches $w_q$.
\item\label{FT:FL5} \emph{Paths.} Almost surely finitely many events occur in bounded time; for every $(j,k)$, all event
times, target replicas, admissions, hit decisions and completions, together with the events $\{(j,k)\text{ is sent}\}$
and $\{(j,k)\text{ has a fleet-good send}\}$ (defined below), are measurable.
\end{enumerate}
\end{definition}

\begin{remark}[Reduction to Definition~\ref{A:modelK} under session-sticky execution]\label{FT:rem-sticky}
Under \ref{FT:FL3}, any prior resident idle item of $j$ on $r$ is removed when $(j,k)$ is admitted on $r$, and $j$ cannot
complete another turn while $(j,k)$ runs (\ref{FT:FL2}), so $j$ holds at most one idle item on $r$. When
$r(j,k)=r(j,1)$ for all $k\le T_j$ (and matches any pre-$0$ historical replica of $j$), session $j$ ever visits at most
one replica $r$, any resident idle item of $j$ on $r$ at the admission of $(j,k+1)$ was necessarily produced by $(j,k)$
on $r$, and the hit rule in \ref{FT:FL3} coincides with items~\ref{A:modelK-item} to~\ref{A:modelK-lru} of
Definition~\ref{A:modelK}.
\end{remark}

For a replica $r$ and an event state $S^-$, write $\outreq_r(S^-)$ for the number of requests outstanding (waiting or
running) on replica $r$ in $S^-$, $\mathrm{Out}_{r,-i}(S^-)$ for those belonging to sessions $j\ne i$,
$\mathrm{Out}_{r,\mathrm{nf},-i}(S^-)$ for the non-final subset, and
$L_{\poolM_r}:=\lfloor(\poolM_r-x_{\min})/x_{\min}\rfloor$.

\begin{lemma}[Multi-replica miss certificate and cold-migration penalty]\label{FT:lem-cert}
Assume \ref{FT:FL1} to~\ref{FT:FL3} and \ref{FT:FL5}. On every locally finite path, let $q=(i,k+1)$ ($k\ge1$) be a
follow-up sent at an event $S\ge0$ to replica $r=r(i,k+1)$ whose previous turn $(i,k)$ completed at an event $L\le S$ on
replica $r_{\mathrm{prev}}=r(i,k)$ (or, if $(i,k)$ completed before time~$0$, had pre-$0$ replica
$r_{\mathrm{prev}}=r(i,k)$).
\begin{enumerate}[label=(\alph*),ref=(\alph*),leftmargin=*,itemsep=1pt]
\item\label{FT:cert-mig} \emph{(Cold migration.)} If $r\ne r_{\mathrm{prev}}$, then $q$ misses on replica $r$ in either
retention mode and receives miss work $c^m_{k+1}=c^h_{k+1}+\Delta_{k+1}$.
\item\label{FT:cert-cong} \emph{(Congestion on the target replica.)} Suppose $r=r_{\mathrm{prev}}$. In keep mode, if
$\sum_{p\in\mathrm{Out}_{r,-i}(S^-)}x_p+x_{i,k}>\poolM_r$, then $q$ misses on $r$; in free mode, the same holds with
$\mathrm{Out}_{r,\mathrm{nf},-i}(S^-)$.
\item\label{FT:cert-unif} \emph{(Uniform fleet miss threshold, keep mode.)} Put
$B_{\max}:=\max_{1\le j\le R}(L_{\poolM_j}+1)$. In keep mode, if $\min_{1\le j\le R}\outreq_j(S^-)\ge B_{\max}$, then
$q$ misses for every target replica $r\in\{1,\dots,R\}$.
\end{enumerate}
\end{lemma}
\begin{proof}
\ref{FT:cert-mig} By \ref{FT:FL3}, an item produced by turn $k$ of session $i$ can enter a pool only at the completion of
$(i,k)$ on $r_{\mathrm{prev}}$ (or initially at $t=0$ on $r_{\mathrm{prev}}$), never on $r\ne r_{\mathrm{prev}}$. Thus
replica $r$ holds no turn-$k$ item of $i$ when $q$ is admitted on $r$, so $q$ misses.

\ref{FT:cert-cong} Suppose $r=r_{\mathrm{prev}}$ and $q$ hits at its admission $A$ on $r$. Then turn $k$'s item $s_i$ of
size $x_{i,k}$ was present idle on $r$ after $L$ (or at $t=0$ with recency before~$0$), stays idle on $r$ throughout
$(L,A)$, and is resident just before $A$. Take any $p\in\mathrm{Out}_{r,-i}(S^-)$ (free mode:
$p\in\mathrm{Out}_{r,\mathrm{nf},-i}(S^-)$) belonging to $j\ne i$. Because $p$ is outstanding on $r$ in $S^-$,
$p\prec_r q$, so FCFS without skipping on $r$ admits $p$ before $A$. Just before $A$, either $p$ still runs on $r$
(holding reservation $e_p\ge x_p$ by (H2)), or $p$ completed on $r$ at an event $u$ between $S$ and $A$ (hence after the
insertion of $s_i$), inserting an idle item of $j$ of size $x_p$ on $r$ more recent than $s_i$. That item cannot be
evicted by LRU on $r$ before $A$ without first evicting $s_i$, nor removed by a later admission of $j$ on $r$ before $A$
(since $j$ sends its next request only after $u$, hence $\succ_r q$, admitted after $A$). Distinct sessions $j\ne i$
hold distinct objects on $r$ just before $A$, all distinct from $s_i$, so (Inv$_r$) gives $\sum_px_p+x_{i,k}\le\poolM_r$.

\ref{FT:cert-unif} If $r\ne r_{\mathrm{prev}}$, $q$ misses by~\ref{FT:cert-mig}. If $r=r_{\mathrm{prev}}$, session $i$
has no outstanding request in $S^-$ (\ref{FT:FL2}, \ref{FT:FL3}), so
$|\mathrm{Out}_{r,-i}(S^-)|=\outreq_r(S^-)\ge L_{\poolM_r}+1>(\poolM_r-x_{\min})/x_{\min}$. By (H2),
$\sum_{p\in\mathrm{Out}_{r,-i}(S^-)}x_p+x_{i,k}\ge(L_{\poolM_r}+1)x_{\min}+x_{\min}>\poolM_r$, and~\ref{FT:cert-cong}
gives a miss.
\end{proof}

Call a send $S$ of a follow-up $q=(i,k+1)$ in $\mathfrak L^{(R)}$ \emph{fleet-good} if $r(i,k+1)=r(i,k)=:r$ and
$\sum_{p\in\mathrm{Out}_{r,-i}(S^-)}x_p+x_{i,k}\le\poolM_r$ in keep mode (with $\mathrm{Out}_{r,\mathrm{nf},-i}(S^-)$ in
free mode). By Lemma~\ref{FT:lem-cert}\ref{FT:cert-mig} to~\ref{FT:cert-cong}, every follow-up sent at an event that hits
had a fleet-good send. Write $Q_{\mathrm{fleet}}(t)$ for the number of fresh sessions arrived in $(0,t]$ whose final turn
has not completed by $t$, $\mu_{*,\mathrm{tot}}:=\sum_{r=1}^R\mu_{*,r}$, and
$\Lambda_c:=\mu_{*,\mathrm{tot}}\lmiss=\mu_{*,\mathrm{tot}}/W_m$.

\begin{proposition}[Necessary fleet work-saving share]\label{FT:prop-work}
Assume \ref{FT:FL1} to~\ref{FT:FL5} with (K$_{\rm fm}$), in either retention mode.
\begin{enumerate}[label=(\alph*),ref=(\alph*),leftmargin=*,itemsep=1pt]
\item\label{FT:work-overload} If $\lambda>\mu_{*,\mathrm{tot}}/W_h$, then almost surely
$\liminf_{t\to\infty}Q_{\mathrm{fleet}}(t)/t\ge(\lambda W_h-\mu_{*,\mathrm{tot}})/\Wmax>0$.
\item\label{FT:work-save} Suppose $\lambda>\Lambda_c$ and there is an event $\Omega_{\mathrm{St}}$ with
$P(\Omega_{\mathrm{St}})>0$ on which $Q_{\mathrm{fleet}}(t_i)/t_i\to0$ along some random times $t_i\to\infty$. Then
$W_h<W_m$ and $\lambda\le\mu_{*,\mathrm{tot}}/W_h$, and almost surely on $\Omega_{\mathrm{St}}$, with $\mathrm{Hit}(t)$
and $\mathrm{Good}(t)$ the sets of follow-ups of fresh sessions $m\le N(t)$ sent at events in $(0,t]$ that hit,
respectively have fleet-good sends, and $\mathrm{Pot}(t):=\sum_{m=1}^{N(t)}\sum_{k=2}^{T_m}\Delta_k$,
\begin{multline*}
\liminf_{i\to\infty}\frac{\sum_{q\in\mathrm{Good}(t_i)}\Delta_q}{\mathrm{Pot}(t_i)}\\
\ge\ \liminf_{i\to\infty}\frac{\sum_{q\in\mathrm{Hit}(t_i)}\Delta_q}{\mathrm{Pot}(t_i)}\\
\ge\ h^*_{\mathrm{fleet}}(\lambda):=\frac{1-\Lambda_c/\lambda}{1-W_h/W_m}.
\end{multline*}
\end{enumerate}
\end{proposition}
\begin{proof}
For each fresh session $m\ge1$, put $W^m_m=\sum_{k=1}^{T_m}c^m_k\le\Wmax$, $W^h_m=c^m_1+\sum_{k=2}^{T_m}c^h_k\le\Wmax$,
and $P_m=W^m_m-W^h_m=\sum_{k=2}^{T_m}\Delta_k$. By \ref{FT:FL1}, $(W^m_m,W^h_m,P_m)_{m\ge1}$ are i.i.d.\ with means
$(W_m,W_h,W_m-W_h)$ independent of $(N(t))_{t\ge0}$, so $N(t)/t\to\lambda$, $t^{-1}\sum_{m=1}^{N(t)}W^h_m\to\lambda W_h$,
$t^{-1}\sum_{m=1}^{N(t)}W^m_m\to\lambda W_m$, and $\mathrm{Pot}(t)/t\to\lambda(W_m-W_h)$ almost surely. Total fleet
service in $[0,t]$ is $\sum_{r=1}^R\int_0^t\sigma_r(u)\,du\le\mu_{*,\mathrm{tot}}t$ (\ref{FT:FL4}), while every fresh
session $m\le N(t)$ ended by $t$ received service
$W^m_m-\sum_{k=2}^{T_m}\Delta_k\mathbf 1\{(m,k)\text{ hits}\}\ge W^h_m$, and at most $Q_{\mathrm{fleet}}(t)$ fresh
sessions $m\le N(t)$ have not ended by $t$.

\ref{FT:work-overload} Summing $W^h_m$ over ended fresh sessions gives
$\sum_{m=1}^{N(t)}W^h_m-\Wmax Q_{\mathrm{fleet}}(t)\le\mu_{*,\mathrm{tot}}t$; dividing by $t$ yields the claim.

\ref{FT:work-save} Every fresh session arrives after time~$0$, so all its turns that hit by $t$ are sent at events in
$(0,t]$; Lemma~\ref{FT:lem-cert}\ref{FT:cert-mig} to~\ref{FT:cert-cong} gives $\mathrm{Hit}(t)\subseteq\mathrm{Good}(t)$ in
both modes. Summing actual work over ended fresh sessions $m\le N(t)$ gives
$\sum_{m=1}^{N(t)}W^m_m-\Wmax Q_{\mathrm{fleet}}(t)-\sum_{q\in\mathrm{Hit}(t)}\Delta_q\le\mu_{*,\mathrm{tot}}t$.
Since $P(\Omega_{\mathrm{St}})>0$, evaluating on $\Omega_{\mathrm{St}}$ outside the SLLN null set along $t_i\to\infty$
gives $\liminf_{i\to\infty}t_i^{-1}\sum_{q\in\mathrm{Hit}(t_i)}\Delta_q\ge\lambda W_m-\mu_{*,\mathrm{tot}}>0$. Because
$\sum_{q\in\mathrm{Hit}(t_i)}\Delta_q\le\mathrm{Pot}(t_i)$ and
$t_i^{-1}\mathrm{Pot}(t_i)\to\lambda(W_m-W_h)$, we obtain $\lambda(W_m-W_h)\ge\lambda W_m-\mu_{*,\mathrm{tot}}>0$, hence
$W_h<W_m$ and $\lambda\le\mu_{*,\mathrm{tot}}/W_h$; dividing by $\mathrm{Pot}(t_i)$ yields the display.
\end{proof}

\subsection{Fleet record gates and per-replica strong laws}\label{FT:sec-rg}

To treat both uncapped pack-and-spill routing and pooled per-replica caps in one framework, we extend the record-gate
class $\mathfrak Y$ of Definition~\ref{GB:def} to $R$ parallel replicas with processor-sharing speeds
$\mu_{*,1},\dots,\mu_{*,R}>0$.

\paragraph{Per-replica processor sharing at speed $\mu_{*,r}$.}
Assume on each replica $r\in\{1,\dots,R\}$ the data of \ref{appS:H5} and \ref{appS:H6} (App.~\ref{appS:setting}), except
that replica $r$ has pool $\poolM_r\ge\Emax$ and runs greedy FCFS pool admission with processor sharing at total speed
$\mu_{*,r}>0$: while $m\ge1$ requests run on $r$, each receives service at rate $\mu_{*,r}/m$ (unit-rate processor
sharing is $\mu_{*,r}=1$). By unit rescaling (Lemma~\ref{A:UI-Lem0p}), replica $r$ has the exact sample paths of a
unit-rate processor-sharing replica with rescaled costs $c^{(r),m}_k:=c^m_k/\mu_{*,r}$, $c^{(r),h}_k:=c^h_k/\mu_{*,r}$,
$c_{\min}^{(r)}:=c_{\min}/\mu_{*,r}$ and $\Delta_k^{(r)}:=\Delta_k/\mu_{*,r}$. Write
$\rho_{k,r}(n):=\poolM_r-(n-1)\Emax-x_k$ for the room on replica $r$ at cap $n\ge1$. Recall from App.~\ref{appS:window}
and Theorem~\ref{appS:thm-ps} that $\tau_n(\cdot)$, $u_K(\theta)$ and the miss-share bound
\begin{multline*}
\varepsilon_n^{(r)}(\theta):=\frac{1}{E[T-1]}\Big((n-1)G_Ku_K(\theta)\\
+\sum_{k=1}^{K-1}G_{k+1}\,\tau_n\big(\rho_{k,r}(n)-\bar e_1\theta_k\big)\Big)
\end{multline*}
($\theta\in\{0,\dots,n-1\}^{K-1}$) depend only on $\poolM_r$, $(e_k,x_k)$, the law of $T$ and $n$, not on $\mu_{*,r}$,
the costs or $\bar z$. With unscaled costs $(c^m_k,c^h_k)$ and $w_K(\theta)=\max\{\Delta_{k+1}/(\theta_k+1):\theta_k<n-1\}$,
put
\begin{multline*}
\bar m_n^{(r)}(\theta):=(n-1)G_Kw_K(\theta)\\
+\sum_{k=1}^{K-1}G_{k+1}\Delta_{k+1}\,\tau_n\big(\rho_{k,r}(n)-\bar e_1\theta_k\big),
\end{multline*}
let $\beta_n^{(r)}:=E[m^{*,(r)}]\in[1,n]$ be the constant of Eq.~\eqref{appC1:beta} computed with
$c_{\min}^{(r)}=c_{\min}/\mu_{*,r}$ (so $\beta_n^{(r)}=\beta_n$ when $\mu_{*,r}=1$), put
$m_{*,n}^{(r)}:=\min_{\theta\in\{0,\dots,n-1\}^{K-1}}\bar m_n^{(r)}(\theta)$, and define replica $r$'s certified
processor-sharing rate
\begin{equation}\label{FT:eq-lambdaBr}
\lambda_{B,r}(n):=\left(\frac{W_h+m_{*,n}^{(r)}}{\mu_{*,r}}+\frac{D}{n\,\beta_n^{(r)}}\right)^{-1},
\end{equation}
which equals $\lambda_B(n)$ of Theorem~\ref{appS:thm-ps} when $\mu_{*,r}=1$.

\begin{definition}[Fleet record gates; $\mathfrak Y^{(R)}$ and $\mathfrak Y^{(R)}_{n_1,\dots,n_R}$]\label{FT:def-rg}
Keep the driving data of \ref{appS:H5}, \ref{appS:H6} (Poisson($\lambda$) fresh arrivals, random-count sessions;
$B<\infty$ deterministic bursts and $N_0<\infty$ initial sessions, given-count sessions; i.i.d.\ $\mathrm{Exp}(\bar z)$
tool times, initial residuals included; sizes and costs by turn index with $e_\kappa\le\bar e_1+g(\kappa-1)$,
$\bar x_k=x_k$, $\bar h<1$, $G_2>0$; gate randomness $U_G$ independent of the five families of (P5)). Build an
$R$-replica process by:
\begin{enumerate}[label=(FRG\arabic*),ref=(FRG\arabic*),leftmargin=*,itemsep=1pt]
\item\label{FT:FRG1} \emph{Phases.} A session is \emph{waiting} from its arrival ($0$ if initially waiting) until the
gate refuses it or admits it to some replica $r\in\{1,\dots,R\}$, and \emph{active on $r$} from its admission to $r$ ($0$
if initially active on $r$) until its final turn completes on $r$. Write $\mathrm{Act}_r$ for the set of sessions active
on $r$ and $a_r:=|\mathrm{Act}_r|$ for its count. A refused session leaves for good, sends nothing and holds no item; a
waiting session has no request and no item. The initial state has finitely many waiting sessions and finitely many active
sessions on each replica $r$, obeying (IS) on each $r$.
\item\label{FT:FRG2} \emph{Session-sticky execution after admission.} At its admission to replica $r$, a session sends
turn~$1$ to $r$; turn $k+1$ ($k<T_j$) is sent to $r$ at the end $L_{j,k}+Z_{j,k}$ of its tool call. Once admitted to $r$,
a session is never paused, parked, migrated or removed by the gate, which does nothing to $r$'s pool. Replica $r$ runs
greedy FCFS pool admission, LRU on demand with no refresh, keep or free mode, and processor sharing at speed
$\mu_{*,r}>0$.
\item\label{FT:FRG3} \emph{Fleet events and blind records.} A \emph{fleet event} is an arrival (fresh or burst), the end
of a tool call on some replica $r$, the completion of a request on some replica $r$, or a \emph{gate action}: the refusal
of one waiting session, or the admission of one waiting session to a named replica $r\in\{1,\dots,R\}$. Pool admissions
on $r$ (with their hit decisions and evictions) occur at the same instant as the send or completion on $r$ that triggers
them, as in App.~\ref{appS:blind}. The \emph{fleet blind record} of an event is its time, its kind, the session, the
replica $r$ (for a replica event or an admission to $r$), for a completion the turn index and whether it is final, and
for a gate action whether it refuses or admits to $r$. Let $\mathfrak B^{(R)}_\nu$ be the $P$-completion of the
$\sigma$-field generated by $U_G$ and the first $\nu$ fleet blind records ($\mathfrak B^{(R)}_0$ the $P$-completion of
$\sigma(U_G)$), let $t_\nu$ be the time of event $\nu$ ($t_0=0$), and let $X(u)$ be the state after all fleet events at
times $\le u$.
\item\label{FT:FRG4} \emph{The gate reads the records only.} After event $\nu$, the gate fixes a candidate delay
$c^G_\nu\in[0,\infty]$ ($\infty$ when nobody waits) and, if finite, the refusal of a waiting session or its admission to
some $r\in\{1,\dots,R\}$, as a measurable function of $U_G$ and the first $\nu$ fleet blind records defined on every
history. Each replica $r$ has its deterministic completion candidate delay $c^{(r)}_\nu\in[0,\infty]$ under processor
sharing at speed $\mu_{*,r}$. Event $\nu+1$ is the earliest of the gate candidate, the $R$ replica completion candidates,
the next burst, the next Poisson epoch, and the ends of all tool calls in progress across the $R$ replicas, broken at
equal times by a fixed strict total order (by kind, replica index $1<\dots<R$, and session label) in which a gate
candidate comes first.
\end{enumerate}
$\mathfrak Y^{(R)}$ is the class of processes so built. Given $n_r\in\{1,2,\dots\}\cup\{\infty\}$ ($1\le r\le R$),
$\mathfrak Y^{(R)}_{n_1,\dots,n_R}\subseteq\mathfrak Y^{(R)}$ is the subclass in which, for every $r$ with $n_r<\infty$,
the initial state has $a_r(0)\le n_r$ and the gate never fixes an admission to replica $r$ after an event state with
$a_r=n_r$ (so $a_r\le n_r$ at every event state; $n_r=\infty$ imposes no bound on replica $r$).
\end{definition}

As in App.~\ref{GB:sec}, each session generates at most $2K+1$ fleet events, so almost surely finitely many fleet events
occur in bounded time. ``Record'' in ``fleet record gate'' refers to the fleet blind records of \ref{FT:FRG3} (as in
App.~\ref{GB:sec}, we never say ``blind gate'', to avoid confusion with the parameter-blind rule of
Proposition~\ref{appN:prop-blind}). Write $\mathcal T_r$ for the event that from some finite time onward no follow-up
sent on replica $r$ is admitted with a hit, and $\Omega_{\mathrm{fu},r}$ for the event that infinitely many follow-ups are
sent on replica $r$.

\begin{lemma}[Fleet blind history and per-replica i.i.d.\ admitted marks]\label{FT:lem-blind}
Take any member of $\mathfrak Y^{(R)}$.
\begin{enumerate}[label=(\alph*),ref=(\alph*),leftmargin=*,itemsep=1pt]
\item\label{FT:blind-state} After event $\nu$, the joint blind state across all $R$ replicas (the waiting set with
arrival times, and on each replica $r$ the active sessions with turn index, waiting/running status, remaining work or
tool-call status, plus replica $r$'s pool and recency order) and all replica candidate delays
$c^{(1)}_\nu,\dots,c^{(R)}_\nu$ are functions of the initial state and the first $\nu$ fleet blind records.
\item\label{FT:blind-law} For every $\nu\ge0$ (and at every $(\mathfrak B^{(R)}_\nu)$-stopping index $\hat\nu$ on
$\{\hat\nu<\infty\}$), conditionally on $\mathfrak B^{(R)}_\nu$: (i)~the residuals at $t_\nu$ of all tool calls in
progress across all $R$ replicas are i.i.d.\ $\mathrm{Exp}(\bar z)$; (ii)~the tool times of all tool calls starting after
event $\nu$ are i.i.d.\ $\mathrm{Exp}(\bar z)$; (iii)~the Poisson epochs after $t_\nu$, shifted by $-t_\nu$, form a
Poisson($\lambda$) process; (iv)~the turn counts of all random-count sessions not yet ended (active on any replica,
waiting, refused, or not yet arrived) are independent, with $T_j$ having the law of $T$ given $T>\kappa$ when $j$ has
completed $\kappa\ge0$ turns; and families (i) to (iv) are mutually independent.
\item\label{FT:blind-marks} Fix any replica $r\in\{1,\dots,R\}$. Let $j_{r,1},j_{r,2},\dots$ be the random-count sessions
admitted to replica $r$ in the order of their gate admissions to $r$, and $\alpha_r\le\infty$ their total number. Pad
$(\Xi_{r,a})_{a\ge1}$ by $\Xi_{r,a}:=(T_{j_{r,a}},(Z_{j_{r,a},k})_{k<K})$ for $a\le\alpha_r$ and independent i.i.d.\
copies $\Xi^\circ_{r,a}$ of $(T,(Z_k)_{k<K})$ for $a>\alpha_r$. Then $(\Xi_{r,a})_{a\ge1}$ is i.i.d.\ with the law of
$(T,(Z_k)_{k<K})$.
\end{enumerate}
\end{lemma}
\begin{proof}
\ref{FT:blind-state} Induction on $\nu$, as in Lemma~\ref{GB:lem-path}\ref{GB:path-a}, with the replica tag $r$ updating
only replica $r$ at an admission to $r$, tool-call end on $r$ or completion on $r$, while between events remaining works
on each $r$ decrease at $\mu_{*,r}/|\mathrm{Run}_r|$.

\ref{FT:blind-law} Induction on $\nu$, as in Lemma~\ref{GB:lem-blind}: at $\nu=0$, $U_G$ is independent of the driving
data; at step $\nu\to\nu+1$, the delay to event $\nu+1$ is $\min(c_\nu,X)$ where
$c_\nu=\min(c^G_\nu,c^{(1)}_\nu,\dots,c^{(R)}_\nu,\text{next burst}-t_\nu)$ is $\mathfrak B^{(R)}_\nu$-measurable
by~\ref{FT:blind-state} and \ref{FT:FRG4}, and $X$ consists of the independent exponential residuals of all tool calls in
progress across all $R$ replicas and the Poisson arrival gap in progress. Conditioning on the minimum and minimizer
preserves independent exponential excesses (the elementary fact of Lemma~\ref{appS:lem-blind}); a gate admission to any
$r$ or refusal reads no mark ($T_j$ stays at $\kappa=0$ in family~(iv)) and starts or stops no exponential clock, while a
completion on any $r$ updates only that session's $\kappa$ and starts at most one fresh tool call from family~(ii). The
stopping-index statement decomposes over $\{\hat\nu=\nu\}\in\mathfrak B^{(R)}_\nu$.

\ref{FT:blind-marks} Let $\mathfrak B^{(R)'}_\nu$ be generated by $\mathfrak B^{(R)}_\nu$ and the full marks
$(T_j,(Z_{j,k})_{k<K})$ of all random-count sessions admitted to \emph{any} replica $r'\in\{1,\dots,R\}$ during the first
$\nu$ fleet events. By the induction of Lemma~\ref{GB:lem-marks}, given $\mathfrak B^{(R)'}_\nu$: (a)~tool residuals and
future tool times of given-count sessions are i.i.d.\ $\mathrm{Exp}(\bar z)$; (b)~Poisson epochs after $t_\nu$ form a
Poisson($\lambda$) process; and (c)~the marks of all random-count sessions not yet admitted to any replica by event $\nu$
are i.i.d.\ copies of $(T,(Z_k)_{k<K})$, with (a), (b), (c) mutually independent (every waiting session has been admitted
to no replica by \ref{FT:FRG1}, and the candidates of the gate and of all $R$ replicas, as well as tool-call ends and
finality flags of already-admitted random-count sessions across all $R$ replicas, are $\mathfrak B^{(R)'}_\nu$-measurable).
Fix replica $r$ and let $\nu_{r,a}$ be the fleet event index admitting $j_{r,a}$ to $r$ ($\infty$ if $a>\alpha_r$). On
$\{\nu_{r,a}=\nu+1\}$, $\Xi_{r,1},\dots,\Xi_{r,a-1}$ are $\mathfrak B^{(R)'}_\nu$-measurable, while $j_{r,a}$ enters $r$
from the waiting set and hence belongs to pool~(c) at step $\nu$: given $\mathfrak B^{(R)'}_\nu$ and record $\nu+1$,
$\Xi_{r,a}$ has the law of $(T,(Z_k)_{k<K})$ independently of $(\Xi_{r,1},\dots,\Xi_{r,a-1})$. Summing over $\nu\ge0$ and
adding $\{\nu_{r,a}=\infty\}$ completes the induction on $a$.
\end{proof}

Fix $r\in\{1,\dots,R\}$ and an integer $n\ge1$. For a follow-up $q=(i,k+1)$ sent on replica $r$ whose turn $k$ completed
at fleet event $L_q$ on $r$ and which is sent at fleet event $S_q$ on $r$, define replica $r$'s window counts
$(N_q,N^{\rm ent}_q,Y_q,E^{\rm old}_q,E^{\rm new}_q)$ as in App.~\ref{appS:room} restricted to events and active sessions
on replica $r$. Call $q$ \emph{$(r,n)$-startable} if $a_r\le n$ just after $L_q$, and \emph{$(r,n)$-regular} if at every
event state of its window $a_r\le n$ and every session in $\mathrm{Act}_r$ is a random-count session.

\begin{proposition}[Per-replica window bound, miss share, miss work and cap-idle time in $\mathfrak Y^{(R)}$]\label{FT:prop-rg-rep}
Take any member of $\mathfrak Y^{(R)}$, fix $r\in\{1,\dots,R\}$ and $n\ge1$, and write $R_{r,m}$ for the first $m$
follow-ups sent on replica $r$, $\mathrm{Miss}_{r,m}\subseteq R_{r,m}$ those that miss on $r$,
$\mathrm{NR}_{r,m}\subseteq R_{r,m}$ those not $(r,n)$-regular, and $E^K_{r,m}$ the turn-$K$ completions on $r$ before
the $m$-th send on $r$.
\begin{enumerate}[label=(\alph*),ref=(\alph*),leftmargin=*,itemsep=1pt]
\item\label{FT:rg-win} Let $\hat\nu$ be a $(\mathfrak B^{(R)}_\nu)$-stopping index such that, on $\{\hat\nu<\infty\}$,
event $\hat\nu$ is a non-final completion of turn $k$ of session $i$ on replica $r$, opening the window of $q=(i,k+1)$ on
$r$. For every $\mathfrak B^{(R)}_{\hat\nu}$-measurable integer $\theta\ge0$ and real $c$, on $\{\hat\nu<\infty\}$,
\begin{multline*}
P\big(q\text{ is $(r,n)$-regular,}\\
\bar e_1\theta+\Phi(N_q,Y_q)>c\ \big|\ \mathfrak B^{(R)}_{\hat\nu}\big)\ \le\ \tau_n(c-\bar e_1\theta).
\end{multline*}
\item\label{FT:rg-gen} Almost surely on $\Omega_{\mathrm{fu},r}$, for every $\theta\in\{0,\dots,n-1\}^{K-1}$,
\begin{multline*}
\limsup_{m\to\infty}\frac{1}{m}\Big(|\mathrm{Miss}_{r,m}|-|\mathrm{NR}_{r,m}|\\
-(n-1)u_K(\theta)E^K_{r,m}\\
-\sum_{q\in R_{r,m}}\tau_n\big(\rho_{k_q,r}(n)-\bar e_1\theta_{k_q}\big)\Big)\ \le\ 0.
\end{multline*}
\item\label{FT:rg-bounded} Suppose the process lies in $\mathfrak Y^{(R)}_{n_1,\dots,n_R}$ with $n_r=n<\infty$. Then every
request sent on $r$ is admitted and completes in finite time, every session admitted to $r$ ends in finite time almost
surely, $\Omega_{\mathrm{fu},r}=\{\alpha_r=\infty\}$ up to a null set, and for every $\theta\in\{0,\dots,n-1\}^{K-1}$:
  \begin{enumerate}[label=(\roman*),leftmargin=*,itemsep=1pt]
  \item almost surely on $\Omega_{\mathrm{fu},r}$, the upper limit of $m^{-1}|\mathrm{Miss}_{r,m}|$ as $m\to\infty$ is at
  most $\varepsilon_n^{(r)}(\theta)$, and if $\varepsilon_n^{(r)}(\theta)<1$ then
  $P(\mathcal T_r\cap\Omega_{\mathrm{fu},r})=0$;
  \item almost surely, with $\mathrm{Miss}_r(t)$ the follow-ups sent on $r$ by time $t$ that miss and $A_r(t)$ the number
  of random-count sessions admitted to $r$ by time $t$, there exist finite random variables $C_{r,\epsilon}$ ($\epsilon>0$)
  such that for all $t\ge0$,
  \begin{multline*}
  \sum_{q\in\mathrm{Miss}_r(t)}\Delta_{k_q+1}\ \le\ \bar m_n^{(r)}(\theta)\,A_r(t)\\
  +\epsilon\big(A_r(t)+1\big)+C_{r,\epsilon};
  \end{multline*}
  \item almost surely, with $\mathrm{Idle}_{\mathrm{cap},r}(t)$ the Lebesgue measure of
  $\{u\in[0,t]:a_r(u)=n\text{ and }\outreq_r(u)=0\}$, there exist finite random variables $C'_{r,\epsilon}$
  ($\epsilon>0$) such that for all $t\ge0$,
  \begin{multline*}
  \mathrm{Idle}_{\mathrm{cap},r}(t)\ \le\ \frac{D}{n\,\beta_n^{(r)}}\,A_r(t)\\
  +\epsilon\big(A_r(t)+1\big)+C'_{r,\epsilon}.
  \end{multline*}
  \end{enumerate}
\end{enumerate}
\end{proposition}
\begin{proof}
\ref{FT:rg-win} Run the stopped sequence $(V_{\hat\nu+b})_{b\ge0}$ of Proposition~\ref{GB:prop-window} on
$(\mathfrak B^{(R)}_{\hat\nu+b})_{b\ge0}$, stopping at $\nu_1\wedge\chi$ where $\nu_1$ is the send of $q$ on $r$ and
$\chi$ is the first index in $[\hat\nu,\nu_1)$ after which $a_r>n$ or a given-count session belongs to $\mathrm{Act}_r$.
While $\hat\nu\le\nu<\nu_1\wedge\chi$, at most $n-1$ sessions other than $i$ are in a tool call on replica $r$. Given
$\mathfrak B^{(R)}_\nu$, at event $\nu+1$:
(1)~an arrival, gate refusal, or any admission, tool-call end or completion on $r'\ne r$ leaves $\mathrm{Act}_r$ and
$(N_\nu,Y_\nu,d_\nu)$ unchanged ($V_{\nu+1}=V_\nu$);
(2)~a gate admission to $r$ sends turn~$1$ on $r$ (not in a tool call), leaving $(N_\nu,Y_\nu,d_\nu)$ unchanged if
$\nu+1<\chi$ and setting $V_{\nu+1}=0\le V_\nu$ if $\nu+1=\chi$;
(3)~the end of one of the $m+1$ tool calls in progress on $r$ ($0\le m\le n-1$) hits each of those $m+1$ equal-rate
$\mathrm{Exp}(\bar z)$ clocks on $r$ with conditional probability $1/(m+1)$ by
Lemma~\ref{FT:lem-blind}\ref{FT:blind-law}(i), so (U3) of Proposition~\ref{appS:prop-window} gives conditional mean
$\le V_\nu$;
(4)~a completion on $r$ (since $\nu<\chi$, turn $\kappa$ of a random-count session $j\ne i$ on $r$ with $d_\nu\ge1$)
leaves $(N,Y,d)$ unchanged if $\kappa=K$ and is final with conditional probability $h_\kappa\le\bar h$ if $\kappa<K$ by
Lemma~\ref{FT:lem-blind}\ref{FT:blind-law}(iv), so (U2) gives conditional mean $\le V_\nu$. Bounded convergence yields
\ref{FT:rg-win}.

\ref{FT:rg-gen} By Remark~\ref{FT:rem-sticky}, replica $r$ obeys Lemma~\ref{A:ST-A1}(a) and, during any $(r,n)$-regular
window, Lemmas~\ref{appS:lem-room} and~\ref{appS:lem-counts} on $r$. Assigning each $(r,n)$-startable follow-up on $r$ a
lane $\ell\in\{1,\dots,n\}$ on $r$ as in App.~\ref{GB:sec} and applying~\ref{FT:rg-win} with Lemma~\ref{appS:lem-slots}
on $(\mathfrak B^{(R)}_\nu)$ gives~\ref{FT:rg-gen} as in Theorem~\ref{GB:thm}\ref{GB:thm-a}.

\ref{FT:rg-bounded} Since $a_r\le n<\infty$ at every event state, a running request on $r$ receives rate at least
$\mu_{*,r}/n>0$ and the head waiting request on $r$ is admitted at latest when none runs ($e\le\Emax\le\poolM_r$), so
every sent request on $r$ completes and every session admitted to $r$ ends in finite time almost surely
(Lemma~\ref{GB:lem-path}\ref{GB:path-c}). At most $N_0+B$ given-count sessions exist, so $|\mathrm{NR}_{r,m}|\le C_{1,r}
<\infty$ almost surely for all $m$. By Lemma~\ref{FT:lem-blind}\ref{FT:blind-marks}, the random-count sessions admitted
to $r$ have i.i.d.\ turn counts $(\xi_{r,a})_{a\ge1}$ of law $T$ ($E[T-1]\ge G_2>0$); by the second Borel-Cantelli
lemma, $\{\alpha_r=\infty\}=\Omega_{\mathrm{fu},r}$ up to a null set, and the strong law for $(\xi_{r,a})_{a\ge1}$ yields
(i) and (ii) exactly as in Theorem~\ref{GB:thm}\ref{GB:thm-b}, \ref{GB:thm-c}, \ref{GB:thm-e}.

For~(iii), define the strictly alternating $(\mathfrak B^{(R)}_\nu)$-stopping indices
$0\le\alpha_{r,1}<\beta_{r,1}<\alpha_{r,2}<\beta_{r,2}<\dots$ ($\infty$ when the set is empty) by
$\alpha_{r,1}:=\inf\{\nu\ge0:a_r=n\text{ and }\outreq_r=0\text{ after event }\nu\}$,
$\beta_{r,i}:=\inf\{\nu>\alpha_{r,i}:\text{a tool call on }r\text{ ends at event }\nu\}$, and
$\alpha_{r,i+1}:=\inf\{\nu>\beta_{r,i}:a_r=n\text{ and }\outreq_r=0\text{ after event }\nu\}$; after event $\beta_{r,i}$
($<\infty$) replica $r$ has $\outreq_r=1$, so $\alpha_{r,i+1}>\beta_{r,i}$ strictly. While $\alpha_{r,i}\le\nu<\beta_{r,i}$,
replica $r$ has $a_r=n$ and $\outreq_r=0$, so no completion and no gate admission can occur on $r$ before event
$\beta_{r,i}$. Put $u_{r,i}:=t_{\alpha_{r,i}}$ and $v_{r,i}:=t_{\beta_{r,i}}$ when finite; every instant $u\ge0$ with
$a_r(u)=n$ and $\outreq_r(u)=0$ lies in some $[u_{r,i},v_{r,i})$. By Lemma~\ref{C:T3-LemS3} read on replica $r$ with
rescaled minimum cost $c_{\min}^{(r)}=c_{\min}/\mu_{*,r}$, $u_{r,i+1}\ge v_{r,i}+c_{\min}^{(r)}$ (hence
$v_{r,i+n}\ge v_{r,i}+n c_{\min}^{(r)}$) and $[v_{r,i},u_{r,i+1})$ contains at least $m^*_{r,i}$ follow-up sends on
replica $r$, where $m^*_{r,i}\in\{1,\dots,n\}$ is the functional of Lemma~\ref{C:T3-LemS3}(c) applied to the $n-1$ other
tool residuals on $r$ at event $\beta_{r,i}$.
\begin{itemize}[leftmargin=*,itemsep=1pt]
\item By Lemma~\ref{FT:lem-blind}\ref{FT:blind-law}(i) at $\alpha_{r,i}$, on $\{\alpha_{r,i}<\infty\}$, the $n$ tool
residuals on $r$ at event $\alpha_{r,i}$ are i.i.d.\ $\mathrm{Exp}(\bar z)$ given $\mathfrak B^{(R)}_{\alpha_{r,i}}$, so
$\ell_{r,i}:=v_{r,i}-u_{r,i}$ is $\mathrm{Exp}(\bar z/n)$ given $\mathfrak B^{(R)}_{\alpha_{r,i}}$ and
$\mathfrak B^{(R)}_{\beta_{r,i}}$-measurable ($\beta_{r,i}<\alpha_{r,i+1}$). By Kronecker's lemma
\citep[see][Ch.~12]{williams1991probability} on the $L^2$-bounded martingale
$\sum_{i\ge1}(\ell_{r,i}-\bar z/n)\mathbf 1\{\alpha_{r,i}<\infty\}/i$, $k^{-1}\sum_{i=1}^k\ell_{r,i}\to\bar z/n$ almost
surely on $\{\alpha_{r,i}<\infty\ \forall i\}$.
\item By Lemma~\ref{FT:lem-blind}\ref{FT:blind-law}(i) at $\beta_{r,i}$, on $\{\beta_{r,i}<\infty\}$, event $\beta_{r,i}$
ends strictly one tool call on $r$ (\ref{FT:FRG4}), leaving $n-1$ tool calls in progress on $r$ whose residuals are
i.i.d.\ $\mathrm{Exp}(\bar z)$ given $\mathfrak B^{(R)}_{\beta_{r,i}}$, so
$E[m^*_{r,i}\mid\mathfrak B^{(R)}_{\beta_{r,i}}]=\beta_n^{(r)}$. Let
$\gamma_{r,i}:=\inf\{\nu\ge\beta_{r,i}:t_\nu\ge t_{\beta_{r,i}}+n c_{\min}^{(r)}\}$ ($\infty$ if $\beta_{r,i}=\infty$),
a $(\mathfrak B^{(R)}_\nu)$-stopping index obeying $\beta_{r,i}\le\gamma_{r,i}\le\beta_{r,i+n}$ (since
$t_{\beta_{r,i+n}}\ge t_{\beta_{r,i}}+n c_{\min}^{(r)}$ when $\beta_{r,i+n}<\infty$). Because $\sup_\nu t_\nu=\infty$
almost surely ($\lambda>0$) and $\mathfrak B^{(R)}_0$ is $P$-complete, on $\{\beta_{r,i}<\infty\}$ every tool-call end at
time $<t_{\beta_{r,i}}+n c_{\min}^{(r)}$ has index $<\gamma_{r,i}\le\beta_{r,i+n}$, so
$m^*_{r,i}\mathbf 1\{\beta_{r,i}<\infty\}$ is $\mathfrak B^{(R)}_{\beta_{r,i+n}}$-measurable. Applying Kronecker's lemma
along each of the $n$ residue classes modulo $n$ gives $k^{-1}\sum_{i=1}^km^*_{r,i}\to\beta_n^{(r)}$ almost surely on
$\{\alpha_{r,i}<\infty\ \forall i\}$.
\end{itemize}
Let $\kappa_r(t):=\#\{i\ge1:\alpha_{r,i}<\infty\text{ and }u_{r,i}\le t\}$. Counting follow-ups sent on $r$ in the
disjoint windows $[v_{r,i},u_{r,i+1})\subseteq[0,t)$ for $1\le i\le\kappa_r(t)-1$ gives
\[
\sum_{i=1}^{\kappa_r(t)-1}m^*_{r,i}\ \le\ \mathrm{FU}_r(t)\ \le\ (N_0+B)K+\sum_{a=1}^{A_r(t)}(\xi_{r,a}-1).
\]
On $\{\kappa_r(t)\text{ bounded}\}$, $\mathrm{Idle}_{\mathrm{cap},r}(t)\le\sum_{i:\alpha_{r,i}<\infty}\ell_{r,i}<\infty$
almost surely. On $\{\kappa_r(t)\to\infty\}$, $\alpha_{r,i}<\infty$ for all $i$, so $\mathrm{FU}_r(t)\to\infty$ and
$A_r(t)\to\infty$ almost surely, $\kappa_r(t)\le A_r(t)(E[T-1]/\beta_n^{(r)}+o(1))$, and
$\mathrm{Idle}_{\mathrm{cap},r}(t)\le\sum_{i=1}^{\kappa_r(t)}\ell_{r,i}
\le\frac{D}{n\,\beta_n^{(r)}}A_r(t)+o(A_r(t))$ almost surely, giving~(iii).
\end{proof}

\subsection{Uncapped routing regimes: absorption, balanced collapse and pack-and-spill}\label{FT:sec-uncapped}

For each replica $r\in\{1,\dots,R\}$, write $\sigma_{0,r}$ for the end of the last tool call initially in progress at
time~$0$ on replica $r$ ($\sigma_{0,r}=0$ if none is initially in progress on $r$).

\begin{theorem}[Routing regimes on uncapped replicas]\label{FT:thm-uncapped}
Consider $R\ge2$ uncapped parallel replicas of \modelK{} with pools $\poolM_1,\dots,\poolM_R\ge\Emax$, individual
all-miss boundaries $\lambda_{c,r}:=\mu_{*,r}\lmiss$ ($\mu_{*,r}>0$), and fleet all-miss boundary
$\Lambda_c:=\sum_{r=1}^R\lambda_{c,r}=\lmiss\sum_{r=1}^R\mu_{*,r}$.
\begin{enumerate}[label=(\roman*),ref=(\roman*),leftmargin=*,itemsep=2pt]
\item\label{FT:unc-sub} \emph{(Subcritical absorption and burst diversion, $\lambda<\Lambda_c$.)} Assume
\textup{\textsc{Model}} ((K$_{\rm fm}$), (C), (H1), (H2)), \textup{\textsc{Greedy}} and \textup{\textsc{Speed}} with
speed $\mu_{*,r}>0$ on each replica $r$ (Corollary~\ref{A:TH1-CorS}), in keep or free mode, from any finite initial state
and any finite pre-assigned deterministic burst schedule, with driving data obeying \ref{FT:FL1}.
  \begin{enumerate}[label=(\alph*),leftmargin=*,itemsep=1pt]
  \item Under proportional session-sticky routing (each fresh session routed independently at arrival to replica $r$ with
  probability $p_r:=\mu_{*,r}/\sum_{j=1}^R\mu_{*,j}$), almost surely every replica $r\in\{1,\dots,R\}$ is empty a
  positive fraction of the time ($\liminf_{t\to\infty}t^{-1}|\{u\le t:a_r(u)=0\}|\ge c_{e,r}>0$) and, if $G_2>0$, has
  positive long-run follow-up hit share and $P(\mathcal T_r)=0$.
  \item Suppose $\lambda<\Lambda_c-\lambda_{c,1}$ and consider the \emph{drain-then-balance} session-sticky router that
  routes fresh arrivals in $(0,t_B]$ independently with weights $(p_1,\dots,p_R)$, routes fresh arrivals in
  $(t_B,\tau_{\mathrm{drain},1}]$ independently to replica $r\in\{2,\dots,R\}$ with probability
  $\tilde p_r:=\mu_{*,r}/\sum_{j=2}^R\mu_{*,j}$, where $\tau_{\mathrm{drain},1}:=\inf\{t\ge t_B:a_r(t)=0\text{ for }r=1\}$,
  and reverts to independent proportional weights $(p_1,\dots,p_R)$ across $\{1,\dots,R\}$ after $\tau_{\mathrm{drain},1}$.
  Then $\tau_{\mathrm{drain},1}<\infty$ almost surely, every replica $r\in\{1,\dots,R\}$ is empty a positive fraction of
  the time almost surely, and if $G_2>0$ then $P(\bigcup_{r=1}^R\mathcal T_r)=0$.
  \end{enumerate}
\item\label{FT:unc-sup} \emph{(Supercritical fleet-wide collapse under load-oblivious proportional sticky and cyclic
routing, $\lambda>\Lambda_c$.)} Under \textup{\textsc{Model}}, \textup{\textsc{Greedy}} and \textup{\textsc{Speed}} with
speed $\mu_{*,r}>0$ on each replica $r$ and driving data obeying \ref{FT:FL1}:
  \begin{enumerate}[label=(\alph*),leftmargin=*,itemsep=1pt]
  \item Under proportional session-sticky routing ($p_r=\mu_{*,r}/\sum_j\mu_{*,j}$), in keep mode or in free mode with
  $G_2>0$, almost surely all $R$ replicas trap permanently, $P(\bigcap_{r=1}^R\mathcal T_r)=1$, and on every replica
  $r\in\{1,\dots,R\}$,
  \[
  \liminf_{t\to\infty}\frac{\outreq_r(t)}{t}\ \ge\ \frac{p_r\lambda-\lambda_{c,r}}{\lmiss\Wmax}\ >\ 0.
  \]
  \item In keep mode, let $\pi:\mathbb N\to\{1,\dots,R\}$ be any deterministic $L$-periodic session-sticky schedule
  ($\pi(m+L)=\pi(m)$) in which replica $r$ appears $L_r\ge1$ times per period with
  $p_r:=L_r/L=\mu_{*,r}/\sum_j\mu_{*,j}$ (for equal speeds $\mu_{*,r}\equiv\mustar$, standard round-robin $L=R$, $L_r=1$).
  Then $P(\bigcap_{r=1}^R\mathcal T_r)=1$, and
  $\liminf_{t\to\infty}\outreq_r(t)/t\ge(p_r\lambda-\lambda_{c,r})/(\lmiss\Wmax)>0$ almost surely for every
  $r\in\{1,\dots,R\}$.
  \item \emph{(Conditional persistence of aimed containment versus fleet-wide backlog, keep mode.)} At any deterministic
  $t_0>t_B$ and $\delta\in(0,1)$: under i.i.d.\ session-sticky routing with any weights $(p_1,\dots,p_R)$ satisfying
  $p_1\lambda>\lambda_{c,1}$ (whether $\lambda<\Lambda_c$ or $\lambda>\Lambda_c$), on
  $\{\Lambda_{1}(t_0)\ge v_{1,\delta}\}\cap\{\sigma_{0,1}<t_0\}$ (the functional and threshold of
  Theorem~\ref{thm:threshold-full}(ii)\ref{A:thm1-iic} for replica~$1$ at arrival rate $p_1\lambda$),
  $P(\mathcal T_{1,t_0}\mid\mathcal F_{t_0}^{(1)})\ge1-\delta$ while replicas $2,\dots,R$ evolve independently of
  replica~$1$'s initial and burst state; and under proportional sticky or $L$-periodic weighted-cyclic routing at
  $\lambda>\Lambda_c$, there exist deterministic thresholds $v^{\mathrm{cyc}}_{r,\delta}$ such that on
  $\bigcap_{r=1}^R(\{\Lambda_{r}(t_0)\ge v^{\mathrm{cyc}}_{r,\delta/R}\}\cap\{\sigma_{0,r}<t_0\})$,
  $P(\bigcap_{r=1}^R\mathcal T_{r,t_0}\mid\mathcal F^{(R)}_{t_0})\ge1-\delta$.
  \end{enumerate}
\item\label{FT:unc-pack} \emph{(Asymmetric pack-and-spill session routing saves $R-1$ replicas at every rate.)} Assume
\ref{appS:H5} and \ref{appS:H6} on each replica $r\in\{1,\dots,R\}$ with processor sharing at speed $\mu_{*,r}>0$, keep
or free mode. Fix integers $n_1,\dots,n_{R-1}\ge1$. Start from any finite initial state with nobody waiting outside
(even if $a_r(0)>n_r$) and any finite deterministic burst schedule (pre-assigned bursts $b_\ell$ at times $\le t_B$
admitted at arrival with $c^G_\nu=0$ to their given target replica $r(b_\ell)$, even if aimed bursts leave
$a_r(t_B)>n_r$; arrivals in $[0,t_B]$ not pre-assigned admitted by any delay-$0$ non-refusing record-gate rule). After
$t_B$, route every arriving session at arrival ($c^G_\nu=0$, no external queue, no refusal) to the smallest index
$r\in\{1,\dots,R-1\}$ with $a_r<n_r$, and to sacrificial replica $R$ whenever $a_r\ge n_r$ for all
$r\in\{1,\dots,R-1\}$. Then at every arrival rate $\lambda>0$ (including every $\lambda>\Lambda_c$):
  \begin{enumerate}[label=(\alph*),leftmargin=*,itemsep=1pt]
  \item almost surely, for every $r\in\{1,\dots,R-1\}$, $a_r(t)$ drops to $\le n_r$ at a finite random time
  $\tau_{\mathrm{pack},r}<\infty$ and obeys $a_r(t)\le n_r$ for all $t\ge\tau_{\mathrm{pack},r}$;
  \item $P(\Omega_{\mathrm{fu},r})=1$ and, almost surely,
  $\limsup_{m\to\infty}|\mathrm{Miss}_{r,m}|/m\le\varepsilon_{n_r}^{(r)}(\theta^{(r)})$ for every
  $r\in\{1,\dots,R-1\}$ and every $\theta^{(r)}\in\{0,\dots,n_r-1\}^{K-1}$;
  \item if $\varepsilon_{n_r}^{(r)}(\theta^{(r)})<1$ for some $\theta^{(r)}$ for each $r\in\{1,\dots,R-1\}$ (in
  particular if $\rho_{1,r}(n_r)\ge\bar e_1(n_r-1)$, or on unit-rate calibrated pools at $n_r=n^*(\poolM_r)$ of
  Table~\ref{tab:capcert}), then $P(\bigcup_{r=1}^{R-1}\mathcal T_r)=0$ at every $\lambda>0$.
  \end{enumerate}
\end{enumerate}
\end{theorem}
\begin{proof}
\emph{Part~\ref{FT:unc-sub}(a) and Part~\ref{FT:unc-sup}(a).} Let $(\xi_m)_{m\ge1}$ (carried by $U_G$) be i.i.d.\ in
$\{1,\dots,R\}$ with $P(\xi_m=r)=p_r$. By Poisson thinning and \ref{FT:FL1} (including i.i.d.\ fresh size vectors and
independent per-replica initial residuals and server randomness $U_1,\dots,U_R$), the fresh arrivals routed to replica
$r$ form $R$ mutually independent single-replica driving families obeying (P5) at rates
$p_r\lambda=\lambda_{c,r}(\lambda/\Lambda_c)$ (Remark~\ref{FT:rem-sticky}). Corollary~\ref{A:TH1-CorS}(i) for
$\lambda<\Lambda_c$ ($p_r\lambda<\lambda_{c,r}$ for all $r$) gives~\ref{FT:unc-sub}(a); Corollary~\ref{A:TH1-CorS}(ii)
for $\lambda>\Lambda_c$ ($p_r\lambda>\lambda_{c,r}$ for all $r$) gives $P(\mathcal T_r)=1$ and the linear growth bound on
every $r$, hence $P(\bigcap_{r=1}^R\mathcal T_r)=1$. Similarly, under any i.i.d.\ sticky weights $(p_1,\dots,p_R)$ with
$p_1\lambda>\lambda_{c,1}$ in keep mode, Corollary~\ref{A:TH1-CorS}(ii) on replica~$1$ gives the first half
of~\ref{FT:unc-sup}(c).

\emph{Part~\ref{FT:unc-sub}(b).} Let $\mathcal G_1$ be generated by replica~$1$'s initial state and initial tool
residuals $(Z_c)_{c\in\mathcal C_{0,1}}$, replica~$1$'s burst sessions with their tool times, replica~$1$'s thinned
Poisson($p_1\lambda$) arrivals on $(0,t_B]$ with their turn counts, size vectors and tool times, and $U_1$. By Poisson
thinning and \ref{FT:FL1}, $\mathcal G_1$ is independent of all driving data and randomness $U_2,\dots,U_R$ of replicas
$2,\dots,R$ on $(0,t_B]$ and of the entire post-$t_B$ fleet Poisson process, marks, sizes, tool times and routing coins.
Comparing the process with the auxiliary replica-$1$ process receiving no fresh arrivals after $t_B$ shows that
$\tau_{\mathrm{drain},1}$ is $\mathcal G_1$-measurable and finite almost surely (at most $N_0+B+N(t_B)<\infty$ sessions
enter replica~$1$ before $\tau_{\mathrm{drain},1}$, served at rate $\mu_{*,1}>0$ whenever a request runs, with
\textup{\textsc{Greedy}} admitting the head when none runs, and at most $K-1$ finite tool calls each). Condition on
$\mathcal G_1$, fixing $\tau_{\mathrm{drain},1}=t_1\in[t_B,\infty)$ on a probability-one event.
\begin{itemize}[leftmargin=*,nosep]
\item Replica~$1$ is empty at $t_1$ ($a_1(t_1)=0$, no residual tool calls) and after $t_1$ receives an independent
thinned Poisson($p_1\lambda$) stream with $p_1\lambda<\lambda_{c,1}$; Corollary~\ref{A:TH1-CorS}(i) shifted to $t_1$
gives the conclusions on replica~$1$.
\item Fix $r\in\{2,\dots,R\}$. On $(0,t_1]$, replica $r$ receives an independent piecewise-constant thinned Poisson stream
(rate $p_r\lambda$ on $(0,t_B]$, rate $\tilde p_r\lambda$ on $(t_B,t_1]$), independent of its post-$t_1$ thinned
Poisson($p_r\lambda$) stream ($p_r\lambda<\lambda_{c,r}$, since $\lambda<\Lambda_c-\lambda_{c,1}<\Lambda_c$). Decompose the sample space of replica $r$ over $\ell=N^{\mathrm{arr}}_r(t_1)$ and the finite set
$\Gamma_{\mathrm{ns}}\subseteq\mathcal C_{r,\le\ell}$ of unstarted tool calls at $t_1$, where
$\mathcal C_{r,\le\ell}\subseteq\mathcal C_r\setminus\mathcal C_{0,r}$ indexes the post-$0$ tool calls of replica $r$'s
initial, burst and first $\ell$ fresh sessions (read as in Steps~1 and~2 of Lemma~\ref{A:LF-Lem6} by freezing only
$(Z_c)_{c\in\Gamma_{\mathrm{ns}}}=+\infty$, which leaves the path on $[0,t_1]$ unchanged). Let
$\mathcal K_{\ell,\Gamma_{\mathrm{ns}}}$ be generated by $U_r$, replica $r$'s initial state and initial residuals
$(Z_c)_{c\in\mathcal C_{0,r}}$, replica $r$'s arrival point process on $(0,t_1]$, the turn counts and size vectors of
replica $r$'s initial, burst and first $\ell$ fresh sessions, and
$(Z_c)_{c\in\mathcal C_{r,\le\ell}\setminus\Gamma_{\mathrm{ns}}}$. On the
$\mathcal K_{\ell,\Gamma_{\mathrm{ns}}}$-measurable event $\{N^{\mathrm{arr}}_r(t_1)=\ell,\
\text{unstarted set in }\mathcal C_{r,\le\ell}=\Gamma_{\mathrm{ns}}\}$, conditioning on
$\mathcal K_{\ell,\Gamma_{\mathrm{ns}}}$ fixes a
deterministic finite state $X_r(t_1)$ (with deterministic remaining turn counts, sizes and in-progress residuals at $t_1$)
and a deterministic shifted server rule
$\hat\sigma_r(\hat{\mathcal E}_m,\cdot):=\sigma_r(\mathcal E^{(r)}_{[0,t_1]}\oplus\hat{\mathcal E}_m,U_r,\cdot)$ still
obeying \textup{\textsc{Greedy}} and \textup{\textsc{Speed}} at speed $\mu_{*,r}$, while the post-$t_1$
Poisson($p_r\lambda$) stream (with i.i.d.\ turn counts and size vectors) and all tool times in $\Gamma_{\mathrm{ns}}$ and
of post-$t_1$ arrivals remain mutually independent and i.i.d.\ of their original laws. Applying
Corollary~\ref{A:TH1-CorS}(i) conditionally on $\mathcal K_{\ell,\Gamma_{\mathrm{ns}}}$ and integrating by Fubini yields
\ref{FT:unc-sub}(b).
\end{itemize}

\emph{Part~\ref{FT:unc-sup}(b) and second half of~(c).} Fix $r\in\{1,\dots,R\}$. Under the deterministic $L$-periodic map
$\pi$, replica $r$ sees only its own sessions (Remark~\ref{FT:rem-sticky}). Normalize time/work units on $r$ by
$\mu_{*,r}$ (Lemma~\ref{A:UI-Lem0p}), so $\mu_{\mathrm{hi},r}=\mu_{\infty,r}=1$, $b'_r=1$, and replica $r$'s normalized
load parameter is $p_r\lambda W_m/\mu_{*,r}=\lambda/\Lambda_c>1$. Fix $\rho'_r\in(1,\lambda/\Lambda_c)$ and deterministic
$t_0>t_B$, and build replica $r$'s forced-miss process $X^{F,(r)}_{t_0}$ as in Definition~\ref{A:UI-DefXF} on replica
$r$'s arrival subsequence $\{m:\pi(m)=r\}$. Lemmas~\ref{A:UI-LemA} and~\ref{A:UI-LemCpp} are pathwise and hold unchanged.
In Lemma~\ref{A:UI-LemEfminf} on replica $r$:
\begin{itemize}[leftmargin=*,itemsep=1pt]
\item By Lemma~\ref{A:LF-Lem6}\ref{A:LF-Lem6a} on the joint fleet construction at deterministic $t_0$, the shifted fleet
Poisson($\lambda$) process $\Pi_{t_0}$ (with count $N_{\Pi_{t_0}}(s)$ in $(0,s]$ and i.i.d.\ marks
$(\tilde T_l)_{l\ge1}$) is independent of $\mathcal F^{(R)}_{t_0}$, while the router phase
$\phi_0:=N(t_0)\bmod L\in\{0,\dots,L-1\}$ is $\mathcal F^{(R)}_{t_0}$-measurable, and the $a$-th post-$t_0$ fresh arrival
routed to $r$ has fleet fresh label $N(t_0)+l_{r,\phi_0}(a)$, where $l_{r,\phi}(a)$ is the $a$-th index in
$I_{r,\phi}:=\{l\ge1:\pi(\phi+l)=r\}$.
\item For every $\phi\in\{0,\dots,L-1\}$ and $s\ge0$, the count
$M_{r,\phi}(s):=\#\{l\le N_{\Pi_{t_0}}(s):l\in I_{r,\phi}\}$ satisfies
$p_rN_{\Pi_{t_0}}(s)-L_r\le M_{r,\phi}(s)\le p_rN_{\Pi_{t_0}}(s)+L_r$, so on
$H_{t_0}:=\{N_{\Pi_{t_0}}(s)\le2\lambda s+C_H\ \forall s\ge0\}$, replica $r$ receives at most
$2(p_r\lambda)s+(p_rC_H+L_r)$ arrivals in $(t_0,t_0+s]$ for every phase $\phi$.
\item Likewise, $A^m_{r,\phi}(s):=\sum_{l\le N_{\Pi_{t_0}}(s),\,l\in I_{r,\phi}}\sum_{k=1}^{\tilde T_l}c^{(r),m}_k$ obeys
$s^{-1}A^m_{r,\phi}(s)\to p_r\lambda(W_m/\mu_{*,r})=\lambda/\Lambda_c>\rho'_r$ almost surely as $s\to\infty$. Since
$A^m_{r,\phi}$ is non-decreasing, $\inf_{s\ge0}(A^m_{r,\phi}(s)-\rho'_rs)>-\infty$ almost surely for each
$\phi\in\{0,\dots,L-1\}$; choosing $C^{\mathrm{cyc}}_{G,r}\ge0$ with
$\max_{0\le\phi<L}P(\inf_{s\ge0}(A^m_{r,\phi}(s)-\rho'_rs)<-C^{\mathrm{cyc}}_{G,r})\le\delta/3$ and $P(H^c)\le\delta/3$
gives $P(G_{t_0,r}^c\mid\mathcal F^{(R)}_{t_0})+P(H_{t_0}^c\mid\mathcal F^{(R)}_{t_0})\le2\delta/3$.
\item Steps~4 to~9 of Lemma~\ref{A:UI-LemEfminf} (with $\eta_r$ at arrival rate $p_r\lambda$, $C^{\mathrm{cyc}}_{H,r}:=p_rC_H+L_r$
and $C^{\mathrm{cyc}}_{G,r}$) yield $v^{\mathrm{cyc}}_{r,\delta}$ such that
$P(\mathcal T_{r,t_0}\mid\mathcal F^{(R)}_{t_0})\ge P(\mathcal B_{r,t_0}\mid\mathcal F^{(R)}_{t_0})\ge1-\delta$ almost
surely on $\{\Lambda_r(t_0)\ge v^{\mathrm{cyc}}_{r,\delta}\}\cap\{\sigma_{0,r}<t_0\}$; a union bound over $r=1,\dots,R$
with $\delta/R$ proves the second half of~\ref{FT:unc-sup}(c) for the periodic map. For proportional sticky routing,
thinning makes replica $r$'s input an independent Poisson($p_r\lambda$) stream of sessions, so the same bound follows
replica by replica from Lemma~\ref{A:UI-LemEfminf} itself, with the same union bound.
\end{itemize}
For reachability on replica $r$, Lemma~\ref{A:FM-LemDfm} uses only (Hi) and (K$_{\rm fm}$), giving
$\liminf_{m\to\infty}n_{\mathrm{tool},r}(m)<\infty$ almost surely. In any unit window $(m,m+1]$ ($m\ge t_B$), if
$N(m+1)-N(m)\ge L\,N_{0,r}(k)$ (constant positive probability independent of $\mathcal F^{(R)}_m$), replica $r$ receives
at least $L_rN_{0,r}(k)\ge N_{0,r}(k)$ fresh turn-$1$ arrivals regardless of $N(m)\bmod L$, so
Proposition~\ref{A:UI-St2} gives $P(\mathcal T_r)=1$. Finally, Lemma~\ref{A:FM-LemO} uses only (Hi) and $EZ<\infty$, so
$n_{\mathrm{tool},r}(t)/t\to0$ almost surely, and on $\mathcal T_{r,t_0}$ all follow-ups sent on $r$ after $t_0$ miss,
giving $V_r(t)\ge V_r(t_0)+A^m_r(t_0,t]-\mu_{*,r}(t-t_0)$ and
$\liminf_{t\to\infty}\outreq_r(t)/t\ge(p_r\lambda-\lambda_{c,r})/(\lmiss\Wmax)$ as in Corollary~\ref{A:UI-St3}.

\emph{Part~\ref{FT:unc-pack}.} Pre-assigned bursts and active counts $a_1,\dots,a_{R-1}$ are read from the fleet blind
records (Lemma~\ref{FT:lem-blind}\ref{FT:blind-state}), so the entire process belongs to $\mathfrak Y^{(R)}$.

(a) Fix $r\in\{1,\dots,R-1\}$. After $t_B$, no session is admitted to replica $r$ from an event state with $a_r\ge n_r$.
If $a_r(t_B)\le n_r$, take $\tau_{\mathrm{pack},r}=t_B$. If $a_r(t_B)=M_0>n_r$, then until the first time
$\tau_{\mathrm{pack},r}\ge t_B$ with $a_r(t)\le n_r$, no session enters $r$, at most $M_0$ sessions run on $r$ at service
rate $\ge\mu_{*,r}/M_0>0$ per running request (head admitted when none runs), and each has $\le K$ turns and $\le K-1$
finite tool calls, so $\tau_{\mathrm{pack},r}<\infty$ almost surely and $a_r(t)\le n_r$ for all
$t\ge\tau_{\mathrm{pack},r}$.

(b) and (c) Fix $r\in\{1,\dots,R-1\}$. Once $t\ge\tau_{\mathrm{pack},r}$, $a_r(t)\le n_r$, so every session active on $r$ at
or after $\tau_{\mathrm{pack},r}$ ends in finite time almost surely; hence all (at most $N_0+B$) given-count sessions ever
admitted to $r$ end by some finite $\tau^*_r\ge\tau_{\mathrm{pack},r}$ almost surely, every follow-up on $r$ whose window
opens after $\tau^*_r$ is $(r,n_r)$-regular, and $|\mathrm{NR}_{r,m}|\le C_{1,r}<\infty$ almost surely for all $m$. To
see $P(\alpha_r=\infty)=1$, suppose replica $r$ admitted only finitely many sessions on an event $E_0$. Almost surely on
$E_0$ there is a finite random time $T_{\mathrm{emp}}\ge\max_{1\le j\le r}\tau_{\mathrm{pack},j}$ such that
$a_r(u)=0<n_r$ and $a_j(u)\le n_j$ ($1\le j<r$) for all $u\ge T_{\mathrm{emp}}$. Choose
$\varepsilon_0\in\big(0,\,\min(1,\,c_{\min}/\max_{1\le j\le R}\mu_{*,j})\big)$. Because $\varepsilon_0<1$, the windows
$(m,m+\varepsilon_0]$ ($m\in\mathbb N$) are pairwise disjoint; and for any integer $m>T_{\mathrm{emp}}$ and each $j<r$,
at most $n_j$ sessions are active on replica $j$ at time $m$, while any session newly admitted to replica $j$ in
$(m,m+\varepsilon_0]$ sends turn~$1$ of work $c^m_1\ge c_{\min}$ at total rate $\le\mu_{*,j}$, taking duration at least
$c_{\min}/\mu_{*,j}>\varepsilon_0$, so it cannot complete in $(m,m+\varepsilon_0]$; with $a_j(m+\varepsilon_0)\le n_j$,
replica $j$ admits at most $2n_j$ sessions during $(m,m+\varepsilon_0]$. Hence replicas $1,\dots,r-1$ combined admit at
most $2\sum_{j=1}^{r-1}n_j$ arrivals in $(m,m+\varepsilon_0]$. By independent Poisson increments on the disjoint windows
$(m,m+\varepsilon_0]$ and the second Borel-Cantelli lemma, $N(m+\varepsilon_0)-N(m)\ge1+2\sum_{j=1}^{r-1}n_j$ occurs for
infinitely many $m\in\mathbb N$ almost surely, hence for some integer $m>T_{\mathrm{emp}}$ almost surely on $E_0$,
routing at least one arrival in $(m,m+\varepsilon_0]$ to replica $r$, a contradiction. Thus $\alpha_r=\infty$ almost
surely; Lemma~\ref{FT:lem-blind}\ref{FT:blind-marks} and Proposition~\ref{FT:prop-rg-rep}\ref{FT:rg-gen} then yield~(b)
and~(c) as in Proposition~\ref{FT:prop-rg-rep}\ref{FT:rg-bounded}(i).
\end{proof}

\subsection{Pooled per-replica caps and failure of a global cap}\label{FT:sec-pooled}

Call a member of $\mathfrak Y^{(R)}_{n_1,\dots,n_R}$ ($n_1,\dots,n_R\in\mathbb N$) a \emph{work-conserving free-slot
record gate} if it never refuses a session and, after every fleet event $\nu$ whose blind state has at least one waiting
session and $\{r\in\{1,\dots,R\}:a_r<n_r\}\ne\emptyset$, fixes candidate delay $c^G_\nu=0$ and admits some waiting
session to some replica $r$ with $a_r<n_r$ (this covers FCFS free-slot routing with fixed, cyclic or randomized
tie-breaking among free replicas, as well as home-preferred routing that escapes immediately to a free replica at turn~$1$
when its home replica is at cap). Write $Q_{\mathrm{gate}}(u)$ for the number of sessions waiting outside the gate in
$X(u)$, and $\Omega_Q$ for the event that for some rational $t_1\ge0$, $Q_{\mathrm{gate}}(u)>0$ for every $u\ge t_1$.

For part~\ref{FT:pool-any} below, define the homogeneous $R$-replica gated class $\mathfrak X^{(R)}_{n,\dots,n}$ on
common pool $\poolM\ge\Emax$ and equal per-replica caps $n\ge1$ by keeping the driving data of \ref{appS:H3} (with
$a_r(0)\le n$ on each $r$) and $U=(U_G,U_1,\dots,U_R)$, a single FCFS external gate queue $Q_{\mathrm{gate}}$ that never
refuses a session, and on each
replica $r\in\{1,\dots,R\}$ session-sticky execution after admission with FCFS pool admission, LRU on demand with no
refresh, keep or free mode, the model's hit rule, (I) and a non-anticipating server obeying normalized (W$_\mu$)
($\sigma_r(t)\le1$ always; $\sigma_r(t)\ge\mu\in(0,1]$ while some request runs on $r$): after joint event $\nu$, whenever
$Q_{\mathrm{gate}}>0$ and $F_\nu:=\{r:a_r<n\}\ne\emptyset$, the combined endogenous candidate has delay~$0$ and admits
the head of $Q_{\mathrm{gate}}$ to $r^*(\mathcal E^{(R)}_\nu,U)\in F_\nu$ (measurable in $(\mathcal E^{(R)}_\nu,U)$,
defaulting off-path to $\min F_\nu$), and otherwise is the earliest of the $R$ replica server candidates (broken by
$1<\dots<R$), with gate candidates winning ties first as in Definition~\ref{C:G1-Def11}(e). Let $(\mathcal F^{(R)}_t)$ be
the completed joint filtration (revealing turn counts and size vectors at arrival, tool times at tool-call ends, and $U$).

\begin{theorem}[Pooled per-replica caps]\label{FT:thm-pooled}
Fix $R\ge2$.
\begin{enumerate}[label=(\roman*),ref=(\roman*),leftmargin=*,itemsep=2pt]
\item\label{FT:pool-ps-hits} \emph{(Per-replica hits and zero trap at every rate.)}
Assume \ref{appS:H5} and \ref{appS:H6} on each replica $r\in\{1,\dots,R\}$ with pools $\poolM_1,\dots,\poolM_R\ge\Emax$,
processor-sharing speeds $\mu_{*,1},\dots,\mu_{*,R}>0$, keep or free mode, and caps $n_1,\dots,n_R\ge1$. Under every
work-conserving free-slot record gate of the class $\mathfrak Y^{(R)}_{n_1,\dots,n_R}$ and at every arrival rate
$\lambda>0$:
  \begin{enumerate}[label=(\alph*),leftmargin=*,itemsep=1pt]
  \item $P(\Omega_{\mathrm{fu},r})=1$ and, almost surely,
  $\limsup_{m\to\infty}m^{-1}|\mathrm{Miss}_{r,m}|\le\varepsilon_{n_r}^{(r)}(\theta^{(r)})$ on every replica
  $r\in\{1,\dots,R\}$ and for every $\theta^{(r)}\in\{0,\dots,n_r-1\}^{K-1}$;
  \item if for each $r\in\{1,\dots,R\}$ there exists $\theta^{(r)}$ with $\varepsilon_{n_r}^{(r)}(\theta^{(r)})<1$ (in
  particular if $\rho_{1,r}(n_r)\ge\bar e_1(n_r-1)$), then $P(\bigcup_{r=1}^R\mathcal T_r)=0$.
  \end{enumerate}
\item\label{FT:pool-ps-stab} \emph{(Additive stability and operational ceiling.)}
Under the hypotheses of~\ref{FT:pool-ps-hits}, define $\lambda_{B,r}(n_r)$ by~\eqref{FT:eq-lambdaBr} and put
$\Lambda_B(n_1,\dots,n_R):=\sum_{r=1}^R\lambda_{B,r}(n_r)$. For every $\lambda<\Lambda_B(n_1,\dots,n_R)$, almost surely
the gate queue is empty at arbitrarily large times ($P(\Omega_Q)=0$). Conversely, for every member of
$\mathfrak Y^{(R)}_{n_1,\dots,n_R}$ that refuses no session, if
\begin{multline*}
\lambda\ >\ \Lambda_{\mathrm{ceil}}(n_1,\dots,n_R)\\
:=\sum_{r=1}^R\min\left(\frac{n_r}{D+W_h/\mu_{*,r}},\ \frac{\mu_{*,r}}{W_h}\right),
\end{multline*}
then almost surely $\liminf_{t\to\infty}Q_{\mathrm{gate}}(t)/t\ge\lambda-\Lambda_{\mathrm{ceil}}(n_1,\dots,n_R)>0$ (and
for equal speeds $\mu_{*,r}\equiv\mustar$ and equal caps $n_r\equiv n$, the same lower bound holds for every FCFS
non-refusing gate in $\mathfrak L^{(R)}$ keeping $a_r(t)\le n$ on each replica under (K$_{\rm fm}$)).
\item\label{FT:pool-any} \emph{(Homogeneous fleet, any non-anticipating server obeying (W$_\mu$) and (I) under (TM).)}
In $\mathfrak X^{(R)}_{n,\dots,n}$ under \ref{appS:H2}, \ref{appS:H3} and (TM), with $\lambda_A(n,\theta)$ and
$\varepsilon^A_n(t)$ of Theorem~\ref{appS:thm-any}:
  \begin{enumerate}[label=(\alph*),leftmargin=*,itemsep=1pt]
  \item if $\lambda<R\,\lambda_A(n,\theta)$ for some $\theta\in\mathbb Z_{\ge0}^{K-1}$, then $P(\Omega_Q)=0$;
  \item at every $\lambda>0$, almost surely on the event $E_\infty$ that infinitely many fresh sessions complete their
  final turn across the fleet, the share of misses among the first $m$ follow-ups sent across the fleet (in send-event
  order) has upper limit at most $\varepsilon^A_n(t)$ for every integer $t\ge0$, and if $\varepsilon^A_n(t)<1$ for some
  $t$, no fleet-wide trap occurs on $E_\infty$.
  \end{enumerate}
\end{enumerate}
\end{theorem}
\begin{proof}
\emph{Part~\ref{FT:pool-ps-hits}.} By Proposition~\ref{FT:prop-rg-rep}\ref{FT:rg-bounded}, it suffices to show
$P(\alpha_r=\infty)=1$ for each $r\in\{1,\dots,R\}$. If replica $r$ admitted only finitely many sessions on an event
$E_0$, then almost surely on $E_0$ there would be a finite $T_{\mathrm{emp}}\ge t_B$ with $a_r(u)=0<n_r$ for all
$u\ge T_{\mathrm{emp}}$. Because the gate is work-conserving on free slots and wins ties first (\ref{FT:FRG4}),
$Q_{\mathrm{gate}}(u)=0$ for all $u\ge T_{\mathrm{emp}}$ and every fresh arrival after $T_{\mathrm{emp}}$ is admitted at
its arrival instant to some replica. Choosing
$\varepsilon_0\in\big(0,\,\min(1,\,c_{\min}/\max_{1\le j\le R}\mu_{*,j})\big)$, the $R-1$ replicas $j\ne r$ combined can
admit at most $2\sum_{j\ne r}n_j$ sessions in any disjoint window $(m,m+\varepsilon_0]$ ($m\in\mathbb N$,
$m>T_{\mathrm{emp}}$), so $N(m+\varepsilon_0)-N(m)\ge1+2\sum_{j\ne r}n_j$ for infinitely many $m\in\mathbb N$ almost
surely forces an admission to replica $r$ on $E_0$, giving $P(E_0)=0$.

\emph{Part~\ref{FT:pool-ps-stab}.} Fix rational $t_1\ge0$ and work on
$\Omega_Q(t_1):=\{Q_{\mathrm{gate}}(u)>0\ \forall u\ge t_1\}$. For every $u\ge t_1$, since $Q_{\mathrm{gate}}(u)>0$ after
all delay-$0$ gate admissions at $u$ and the gate is work-conserving on free slots, every replica is saturated:
$a_r(u)=n_r$ for all $r\in\{1,\dots,R\}$ and $u\ge t_1$. Choose $\theta^{(r)}$ attaining
$\min_\theta\bar m_{n_r}^{(r)}(\theta)$. Outside a countable set of instants (greedy FCFS pool admission on $r$ admits
the head at once when none runs), every $u\in[t_1,t]$ either has a running request on $r$ (counted in
$\mathrm{Busy}_r(t)$, delivering service at rate $\mu_{*,r}$) or has $a_r(u)=n_r$ and $\outreq_r(u)=0$ (counted in
$\mathrm{Idle}_{\mathrm{cap},r}(t)$), so $t-t_1\le\mathrm{Busy}_r(t)+\mathrm{Idle}_{\mathrm{cap},r}(t)$ on
$\Omega_Q(t_1)$. Moreover,
\begin{multline*}
\mu_{*,r}\,\mathrm{Busy}_r(t)\ \le\ (N_0+B)\Wmax
+\sum_{a=1}^{A_r(t)}\Big(c^m_1+\sum_{k=2}^{\xi_{r,a}}c^h_k\Big)\\
+\sum_{q\in\mathrm{Miss}_r(t)}\Delta_{k_q+1},
\end{multline*}
with $A_r(t)\le n_r+\mu_{*,r}t/c_{\min}=O(t)$. By Lemma~\ref{FT:lem-blind}\ref{FT:blind-marks} and
Proposition~\ref{FT:prop-rg-rep}\ref{FT:rg-bounded}(ii) and (iii) (letting $\epsilon\downarrow0$ along rationals), almost
surely on $\Omega_Q(t_1)$ as $t\to\infty$,
\[
t-t_1\ \le\ \mathrm{Busy}_r(t)+\mathrm{Idle}_{\mathrm{cap},r}(t)\ \le\ \frac{A_r(t)}{\lambda_{B,r}(n_r)}+o(t).
\]
Multiplying by $\lambda_{B,r}(n_r)$, summing over $r=1,\dots,R$, and using $\sum_{r=1}^RA_r(t)\le N(t)=\lambda t+o(t)$
gives $\Lambda_B(n_1,\dots,n_R)\le\lambda$ almost surely on $\Omega_Q(t_1)$, forcing $P(\Omega_Q)=0$ when
$\lambda<\Lambda_B(n_1,\dots,n_R)$.

For the converse in $\mathfrak Y^{(R)}_{n_1,\dots,n_R}$ without refusals, each random-count session admitted to replica
$r$ and ended by $t$ was active on $r$ for at least
$Y^{(r)}_{r,a}:=(c^m_1+\sum_{k=2}^{\xi_{r,a}}c^h_k)/\mu_{*,r}+\sum_{k=1}^{\xi_{r,a}-1}Z_{j_{r,a},k}$ (i.i.d.\ of mean
$W_h/\mu_{*,r}+D$ by Lemma~\ref{FT:lem-blind}\ref{FT:blind-marks}) and received service at least
$c^m_1+\sum_{k=2}^{\xi_{r,a}}c^h_k$, while at most $n_r$ admitted sessions on $r$ have not ended by $t$, total active
time on $r$ in $[0,t]$ is $\le n_rt$, and total service on $r$ is $\le\mu_{*,r}t$. The strong law gives
$\limsup_{t\to\infty}A_r(t)/t\le\min\big(n_r/(D+W_h/\mu_{*,r}),\,\mu_{*,r}/W_h\big)$ almost surely, and
$Q_{\mathrm{gate}}(t)\ge N(t)-\sum_{r=1}^RA_r(t)$ yields the linear growth bound. When $\mu_{*,r}\equiv\mustar$ and
$n_r\equiv n$ under any FCFS non-refusing gate in $\mathfrak L^{(R)}$ keeping $a_r(t)\le n$, the fresh sessions admitted
through the gate by $t$ are $1,\dots,A_{\mathrm{gate}}(t)$ in arrival order (with i.i.d.\ $(T_m,(Z_{m,k}))$ under
(K$_{\rm fm}$)), at most $Rn$ have not ended by $t$, total fleet active time is $\le Rnt$, and total fleet service is
$\le R\mustar t$, giving the same bound via $Q_{\mathrm{gate}}(t)\ge N(t)-A_{\mathrm{gate}}(t)$.

\emph{Part~\ref{FT:pool-any}.} Give the fleet $Rn$ slots $(r,\ell)\in\{1,\dots,R\}\times\{1,\dots,n\}$ (least free
$\ell$ on $r$ at gate admission to $r$).
\begin{enumerate}[label=\arabic*.,leftmargin=*,itemsep=1pt]
\item \emph{All-replica frozen continuation and per-replica window tail.} Because $\mathfrak X^{(R)}_{n,\dots,n}$ has one
combined endogenous candidate measurable in $(\mathcal E^{(R)}_\nu,U)$ and reveals marks under (TM) as in \ref{appS:H3},
Proposition~\ref{C:G1-Prop}(a) to (e), Lemma~\ref{D:T1-LemR} and Lemma~\ref{appS:lem-det} apply unmodified to the joint
$R$-replica process on $(\mathcal F^{(R)}_t)$, where $I^{\mathrm{ALL}}_\tau$ is the list of all tool calls in progress
across all $R$ replicas at $\tau$, $R^{\mathrm{ALL}}_{\min}(\tau)$ is their minimum residual, and $\tau+C_\tau$ is the
first appended non-final completion (tool-call start) on any replica. Let $L$ be an $(\mathcal F^{(R)}_t)$-stopping time
starting a tool call of session $i$ on replica $r$, $S$ its end, $\tau_0=L$, and
$\tau_{b+1}=\tau_b+\min(C_{\tau_b},R^{\mathrm{ALL}}_{\min}(\tau_b))$ while $\tau_b<S$. At $\tau_b<S$, let
$I^{\mathrm{ALL}}_{\tau_b}$ comprise $i$ plus $m_b\le n-1$ other tool calls on replica $r$ and $k_b\ge0$ tool calls on
replicas $r'\ne r$, let $N_b$ count ends in $(L,\tau_b]$ of tool calls \emph{on replica $r$} of sessions other than $i$,
and put $W_b=f(N_b)$ while $\tau_b<S$ and $W_b=\mathbf 1\{N\ge a\}$ from $S$ on, with $f(a')=\min(1,q_n^{\,a-a'})$ of
Proposition~\ref{appS:prop-window}(a). Given $\mathcal F^{(R)}_{\tau_b}$ and $C_{\tau_b}$: if
$R^{\mathrm{ALL}}_{\min}(\tau_b)\ge C_{\tau_b}$ then $W_{b+1}=f(N_b)$; if
$R^{\mathrm{ALL}}_{\min}(\tau_b)<C_{\tau_b}$, the minimizer in $I^{\mathrm{ALL}}_{\tau_b}$ is uniform over the
$m_b+1+k_b$ i.i.d.\ $\mathrm{Exp}(\bar z)$ residuals, so with probability $\frac{k_b}{m_b+1+k_b}$ it lies on $r'\ne r$
(giving $W_{b+1}=f(N_b)$) and with probability $\frac{m_b+1}{m_b+1+k_b}$ it lies on $r$, where conditional mean is
$\frac{1}{m_b+1}\mathbf 1\{N_b\ge a\}+\frac{m_b}{m_b+1}f(N_b+1)\le f(N_b)$. Thus
$E[W_{b+1}\mid\mathcal F^{(R)}_{\tau_b}]\le W_b$, giving $P(gN_q>c\mid\mathcal F^{(R)}_L)\le\pi_n(c)$, and
Lemma~\ref{appS:lem-slots} holds over the $Rn$ slots $(r,\ell)$.
\item \emph{Fleet-wide miss work and stability.} With common $\rho_k(n)=\poolM-(n-1)\Emax-\bar x_k$,
$c_k=\rho_k(n)-\bar e_1\theta_k$ and $\mathcal K=\{k:c_k\ge0\}$ across all $R$ replicas, summing the miss-work bound of
Theorem~\ref{appS:thm-any} over $r=1,\dots,R$ and using $\sum_{r=1}^RE_r(t)\le N_0+B+N(t)=\lambda t+o(t)$ and
$\sum_{r=1}^R\#\{q\in\mathcal R_r(t):k_q=k\}\le N_0+B+\#\{j\le N(t):T_j\ge k+1\}=\lambda G_{k+1}t+o(t)$ almost surely
(each session is admitted to at most one replica, regardless of the free-slot selector $r^*$), Lemma~\ref{appS:lem-slots}
over the $Rn$ slots gives $\sum_{r=1}^R\sum_{q\in\mathrm{Miss}_r(t)}\Delta_q\le\lambda\,m^A_n(\theta)\,t+o(t)$ almost
surely. Hence $\mu\sum_{r=1}^R\mathrm{Busy}_r(t)\le\lambda(W_h+m^A_n(\theta))t+o(t)$. Running the continuous-time
martingale proof of Lemma~\ref{C:T3-LemS4} on $(\mathcal F^{(R)}_t)$ for each replica $r$ and summing over $r=1,\dots,R$
with $\sum_{r=1}^R\mathrm{FU}_r(t)\le(N_0+B)K+\sum_{j=1}^{N(t)}(T_j-1)=\lambda E[T-1]t+o(t)$ yields
$\sum_{r=1}^R\mathrm{Idle}_{\mathrm{cap},r}(t)\le\lambda\frac{D}{n\beta_n}t+o(t)$. On $\Omega_Q(t_1)$, $a_r(u)=n$ for
every $r$ and $u\ge t_1$, so $R(t-t_1)\le\sum_{r=1}^R(\mathrm{Busy}_r(t)+\mathrm{Idle}_{\mathrm{cap},r}(t))
\le(\lambda/\lambda_A(n,\theta))t+o(t)$, giving $P(\Omega_Q)=0$ whenever $\lambda<R\,\lambda_A(n,\theta)$.
\item \emph{Fleet-wide miss share on $E_\infty$.} Because the gate is FCFS, if $A$ fresh sessions have passed the gate
before the $m$-th fleet follow-up send in $R^{\mathrm{fleet}}_m$, they are the fresh labels $1,\dots,A$, at most $Rn$ of
them have not ended, and on $E_\infty$ infinitely many fresh sessions end so $A\to\infty$, and by $G_2>0$ and
Borel-Cantelli infinitely many follow-ups are sent almost surely. Thus $m\ge\sum_{j=1}^A(T_j-1)-Rn(K-1)$, total session
ends before the $m$-th send are $\le A+N_0+B$, and follow-ups of index $k+1$ in $R^{\mathrm{fleet}}_m$ number at most
$\#\{j\le A:T_j\ge k+1\}+N_0+B$; the $Rn$-slot strong law gives
$\limsup_{m\to\infty}|\mathrm{Miss}^{\mathrm{fleet}}_m|/m\le\varepsilon^A_n(t)$ on $E_\infty$. Moreover, every request $q$
sent to any replica $r$ is admitted on $r$ within $A_q-S_q\le(n-1)\Wmax/\mu<\infty$: only the at most $n-1$ requests
$\prec_r q$ outstanding on $r$ at $S_q^-$ can run before $A_q$, (W$_\mu$) serves at rate $\ge\mu>0$ while one runs, and
(I) admits the next waiting request $\preceq_r q$ at once whenever none runs before $A_q$. Thus $\varepsilon^A_n(t)<1$
excludes a fleet-wide trap on $E_\infty$.
\end{enumerate}
\end{proof}

\begin{proposition}[A global fleet cap does not protect a replica under load-oblivious routing]\label{FT:prop-global}
Consider $R\ge2$ parallel replicas in $\mathfrak L^{(R)}$ with pools $\poolM_1,\dots,\poolM_R\ge\Emax$ behind a single
global FCFS gate of cap $N_{\mathrm{glob}}\ge1$ (a waiting session passes the global gate at once whenever
$\sum_{r=1}^Ra_r<N_{\mathrm{glob}}$, and waits in $Q_{\mathrm{glob}}(t)$ otherwise).
\begin{enumerate}[label=(\alph*),ref=(\alph*),leftmargin=*,itemsep=1pt]
\item\label{FT:glob-hol} \emph{(Head-of-line slot monopolization.)} Suppose each session passing the global gate is routed
independently to replica $r$ with probability $p_r>0$ ($\sum_{r=1}^Rp_r=1$, session-sticky thereafter), driving data obey
\ref{FT:FL1} with (K$_{\rm fm}$), and $\sigma_r(t)\le\mu_{*,r}$. Whenever $p_r\lambda>\mu_{*,r}/W_h$ for some
$r\in\{1,\dots,R\}$, almost surely
$\liminf_{t\to\infty}Q_{\mathrm{glob}}(t)/t\ge\lambda-\mu_{*,r}/(p_rW_h)>0$, regardless of how large $N_{\mathrm{glob}}$
or $\mu_{*,j}$ ($j\ne r$) are (in particular even when $\lambda<\Lambda_B(n_1^*,\dots,n_R^*)$, where $n_r^*$ is the
pool-sized cap of replica $r$). For weights proportional to speed, $p_r=\mu_{*,r}/\sum_j\mu_{*,j}$, the condition reads
$\lambda>\sum_j\mu_{*,j}/W_h$, above every fleet ceiling, so this part binds only for skewed weights.
\item\label{FT:glob-aimed} \emph{(Single-replica pool overflow inside the global budget.)} Under session-sticky execution
in keep mode, if $N_{\mathrm{glob}}\ge L_{\poolM_1}+1$, then on every locally finite path and every interval $(t_0,t_1]$
($t_0\ge0$) such that every event state on replica~$1$ in $(t_0,t_1]$ satisfies $\outreq_1\ge L_{\poolM_1}+1$ (compatible
with $\sum_{r=1}^Ra_r\le N_{\mathrm{glob}}$ whenever $\sum_{r=2}^Ra_r\le N_{\mathrm{glob}}-a_1$), every follow-up sent on
replica~$1$ in $(t_0,t_1]$ misses. Moreover, for $R\ge2$ identical calibrated pools with
$N_{\mathrm{glob}}=R\,n^*(\poolM)$, $(n^*(\poolM),\hat n_\poolM)$ equals
$(\num{CSNSTAR150},\num{CSNHAT150})$, $(\num{CSNSTAR300},\num{CSNHAT300})$, $(\num{CSNSTAR600},\num{CSNHAT600})$ and
$(\num{CSNSTAR956},\num{CSNHAT956})$ across the four pools of Table~\ref{tab:capcert} (Table~\ref{appS:tab-cells}), so
$N_{\mathrm{glob}}\ge2n^*(\poolM)>\hat n_\poolM$ and every room $\rho_k(N_{\mathrm{glob}})<0$ is negative when
$N_{\mathrm{glob}}$ active sessions concentrate on one replica.
\end{enumerate}
\end{proposition}
\begin{proof}
\ref{FT:glob-hol} Because the global gate is FCFS, the fresh sessions passing it by time $t$ are labels
$1,\dots,A_{\mathrm{glob}}(t)$, with $(\xi_m,T_m)_{m\ge1}$ i.i.d.\ ($P(\xi_m=r)=p_r$, independent of $T_m$). At most
$a_r(t)\le N_{\mathrm{glob}}$ of them remain active on replica $r$ at time $t$, while every ended one with $\xi_m=r$
received service $\ge W^h_m$ on $r$, so
$\sum_{m=1}^{A_{\mathrm{glob}}(t)}\mathbf 1\{\xi_m=r\}W^h_m\le\mu_{*,r}t+N_{\mathrm{glob}}\Wmax$. By the strong law,
$\limsup_{t\to\infty}A_{\mathrm{glob}}(t)/t\le\mu_{*,r}/(p_rW_h)$ almost surely, and
$Q_{\mathrm{glob}}(t)\ge N(t)-A_{\mathrm{glob}}(t)$ yields~\ref{FT:glob-hol}.

\ref{FT:glob-aimed} At any follow-up send $S\in(t_0,t_1]$ of session $i$ on replica~$1$, session $i$ has no outstanding
request in $S^-$ (\ref{FT:FL2}, \ref{FT:FL3}), so $|\mathrm{Out}_{1,-i}(S^-)|=\outreq_1(S^-)\ge L_{\poolM_1}+1$ (covered
for both post-$0$ and pre-$0$ previous completions by Lemma~\ref{FT:lem-cert}\ref{FT:cert-cong}), giving a miss. The
calibrated pairs $(n^*(\poolM),\hat n_\poolM)$ satisfy $2n^*(\poolM)>\hat n_\poolM$ in every row, so
$\rho_k(R\,n^*(\poolM))<0$ for all $1\le k\le K-1$ (App.~\ref{appS:rule}).
\end{proof}

\paragraph{What is not proved for parallel replicas.}
\begin{enumerate}[label=F\arabic*.,leftmargin=*,itemsep=1pt]
\item \emph{State-dependent uncapped load balancing.} Theorem~\ref{FT:thm-uncapped}\ref{FT:unc-sup} proves fleet-wide
collapse above $\Lambda_c$ only for load-oblivious proportional sticky and deterministic cyclic/round-robin routing;
state-dependent uncapped routers (such as routing turn~$1$ to the replica with fewest outstanding requests, Table~\ref{appI:tab-fleet})
are not covered.
\item \emph{Mean gate wait, positive recurrence and stationary laws.} Theorem~\ref{FT:thm-pooled} proves weak stability
($P(\Omega_Q)=0$, gate queue empty at arbitrarily large times almost surely), not a mean return-time bound to the empty
fleet state or a stationary distribution, because the $R$ replica states remain coupled when $Q_{\mathrm{gate}}$ empties.
\item \emph{Any-server pooled caps on heterogeneous pools.} Theorem~\ref{FT:thm-pooled}\ref{FT:pool-any} requires equal
pools, equal per-replica caps and (TM); unequal pools or caps under general (W$_\mu$) servers without processor sharing's
blind-record thinning (Lemma~\ref{FT:lem-blind}\ref{FT:blind-marks}) are open.
\item \emph{The four-engine test of App.~\ref{app:fleet}.} That test's three-class mixture has class-dependent turn and
tool laws (two tool-time means), its escape router migrates sessions before later turns (incurring the cold-migration
miss of Lemma~\ref{FT:lem-cert}\ref{FT:cert-mig} rather than obeying \ref{FT:FRG2}), and its per-engine cap
$n_{\mathrm{cap}}=\num{FLTNCAP}$ at \num{FLTPOOL} tokens exceeds $\hat n_\poolM=\num{CSNHAT300}$, where
$\varepsilon_n^{(r)}(\theta)\ge1$.
\item \emph{Failure of a global cap with state-dependent dispatch.} Proposition~\ref{FT:prop-global}\ref{FT:glob-hol} is
a property of load-oblivious routing with skewed weights and holds equally behind per-replica caps fed by the same
routing. Part~\ref{FT:glob-aimed} is conditional on $\outreq_1\ge L_{\poolM_1}+1$, which the proposition does not derive
from $N_{\mathrm{glob}}=R\,n^*$, and its last sentence shows only that the hit-share bound is lost
($\varepsilon\ge1$) when the whole budget sits on one replica, not that follow-ups miss. No result here shows that a
global gate of $R\,n^*$ slots with load-aware or free-slot dispatch fails; the global-cap arm of App.~\ref{app:fleet} is
an empirical observation.
\end{enumerate}